\documentclass[12pt,a4paper]{article}
\usepackage[numbers]{natbib}
\usepackage[T1]{fontenc}
\usepackage[utf8]{inputenc}
\usepackage{lmodern}
\usepackage[english]{babel}
\usepackage{amsmath,amssymb,amsthm}
\usepackage{mathrsfs}
\usepackage[a4paper,margin=25mm]{geometry}
\usepackage{graphicx}
\usepackage[hidelinks]{hyperref}
\newtheorem{theorem}{Theorem}[section]
\theoremstyle{definition}
\newtheorem{definition}[theorem]{Definition}
\theoremstyle{remark}
\newtheorem{remark}[theorem]{Remark}

\newcommand*{\LTIntTitleEN}{How Transformers Learn the Semantic Structure of Language}
\newcommand*{\LTIntSubtitleEN}{Compositionality and Invariants of Internal Representations}
\newcommand*{\LTIntAuthor}{Hennadii Kutomanov}
\newcommand*{\LTIntAffiliation}{Independent researcher}
\newcommand*{\LTIntEmail}{kutomanov.hennadii@gmail.com}

\newcommand*{\LTIntKeywordsEN}{Transformers, Language Models, Internal
  Representations, Semantic Invariants, Compositionality, Mechanistic
  Interpretability, Representation Learning, Gradient-Based Learning,
  Ensemble Algebras, Accommodative Homomorphism}

\hypersetup{
  pdftitle={\LTIntTitleEN. \LTIntSubtitleEN},
  pdfauthor={\LTIntAuthor},
  pdfkeywords={\LTIntKeywordsEN}
}

\newcommand{\LTIntPrintTitle}{%
  \begin{center}
    \parbox{0.8\linewidth}{\centering\LARGE\bfseries\LTIntTitleEN\par}\par
    \smallskip
    {\large\LTIntSubtitleEN\par}
    \bigskip
    {\normalsize\LTIntAuthor\par}
    {\small\LTIntAffiliation\par}
    {\small\href{mailto:\LTIntEmail}{\LTIntEmail}\par}
  \end{center}%
}

\newcommand{\LTIntPrintKeywords}{%
  \begingroup
    \footnotesize
    \noindent\textbf{Keywords:} \LTIntKeywordsEN.\par
  \endgroup
}

\hypersetup{pdftitle={How Transformers Learn the Semantic Structure of Language: Compositionality and Invariants of Internal Representations},pdfauthor={Hennadii Kutomanov}}
\counterwithout{theorem}{section}
\hypersetup{bookmarksdepth=2}
\usepackage{array}
\usepackage{longtable}
\usepackage{capt-of}
\renewenvironment{abstract}
  {\footnotesize\begin{center}\bfseries\abstractname\end{center}\quotation}
  {\endquotation}
\theoremstyle{plain}
\newtheorem{lemma}[theorem]{Lemma}
\newtheorem{proposition}[theorem]{Proposition}
\newtheorem{corollary}[theorem]{Corollary}
\theoremstyle{definition}
\newtheorem{example}[theorem]{Example}
\theoremstyle{plain}
\newcommand{\LeanRepo}{https://github.com/kutomanovhennadii/transformer-semantic-structure/blob/v1.1.0/}
\newcommand{\LeanLink}[2]{\href{\LeanRepo #1}{\texttt{#2}}}
\newcommand{\LeanRow}[2]{\href{\LeanRepo README.md\#statement-#1}{#2}}
\newcommand{\LeanDef}[3]{\expandafter\gdef\csname leanref@#1\endcsname{Lean (\LeanRow{#1}{#2}): #3.}}
\newcommand{\LeanRefPrint}{\ifcsname leanref@\arabic{theorem}\endcsname
  \par\nopagebreak\noindent{\normalfont\footnotesize\raggedright\csname leanref@\arabic{theorem}\endcsname\par}\fi}
\AddToHook{env/theorem/end}{\LeanRefPrint}
\AddToHook{env/proposition/end}{\LeanRefPrint}
\AddToHook{env/lemma/end}{\LeanRefPrint}
\AddToHook{env/corollary/end}{\LeanRefPrint}
\AddToHook{env/definition/end}{\LeanRefPrint}
\AddToHook{env/remark/end}{\LeanRefPrint}
\AddToHook{env/example/end}{\LeanRefPrint}
\LeanDef{1}{definition}{\LeanLink{LTIntRelease/Chapter01/Section01/Definitions.lean\#L15}{ComputationGraph}, \LeanLink{LTIntRelease/Chapter01/Section01/Definitions.lean\#L61}{OperatorType}, \LeanLink{LTIntRelease/Chapter01/Section01/Definitions.lean\#L73}{ArchitectureProfile} \LeanRow{1}{and 9 more}}%
\LeanDef{3}{definition}{\LeanLink{LTIntRelease/Chapter01/Section01/Definitions.lean\#L195}{Division}, \LeanLink{LTIntRelease/Chapter01/Section01/Definitions.lean\#L212}{Live}, \LeanLink{LTIntRelease/Chapter01/Section01/Definitions.lean\#L228}{StateSpace} \LeanRow{3}{and 8 more}}%
\LeanDef{5}{theorem}{\LeanLink{LTIntRelease/Chapter01/Section01.lean\#L29}{domain\_\allowbreak{}of\_\allowbreak{}composition}}%
\LeanDef{6}{definition}{\LeanLink{LTIntRelease/Chapter01/Section01/Definitions.lean\#L283}{IsDependence}, \LeanLink{LTIntRelease/Support/LTabs/A01/Spaces.lean\#L225}{DependsOnOn}, \LeanLink{LTIntRelease/Support/LTabs/A01/Spaces.lean\#L230}{PrefixCausalOn} \LeanRow{6}{and 3 more}}%
\LeanDef{8}{definition}{\LeanLink{LTIntRelease/Chapter01/Section01/Definitions.lean\#L306}{PrefixConsistentSteps}, \LeanLink{LTIntRelease/Support/LTabs/A01/Spaces.lean\#L290}{PrefixConsistentOn}, \LeanLink{LTIntRelease/Chapter03/Section01/Definitions.lean\#L210}{restrict} \LeanRow{8}{and 2 more}}%
\LeanDef{9}{definition}{\LeanLink{LTIntRelease/Chapter01/Section01/Definitions.lean\#L318}{compositeDependence}, \LeanLink{LTIntRelease/Chapter01/Section01/Definitions.lean\#L322}{unionDependence}, \LeanLink{LTIntRelease/Chapter01/Section01/Definitions.lean\#L327}{composeStep} \LeanRow{9}{and 6 more}}%
\LeanDef{10}{theorem}{\LeanLink{LTIntRelease/Chapter01/Section01.lean\#L73}{causal\_\allowbreak{}composition}}%
\LeanDef{11}{definition}{\LeanLink{LTIntRelease/Chapter01/Section02/Definitions.lean\#L25}{PositionalInterface}, \LeanLink{LTIntRelease/Chapter01/Section02/Definitions.lean\#L41}{initialState}, \LeanLink{LTIntRelease/Chapter01/Section02/Definitions.lean\#L46}{FullCausal} \LeanRow{11}{and 3 more}}%
\LeanDef{13}{definition}{\LeanLink{LTIntRelease/Support/LTabs/A04/Normalizer.lean\#L15}{Normalizer}, \LeanLink{LTIntRelease/Support/LTabs/A04/Normalizer.lean\#L25}{Symmetric}, \LeanLink{LTIntRelease/Chapter01/Section02/Definitions.lean\#L73}{weightedSum} \LeanRow{13}{and 6 more}}%
\LeanDef{15}{theorem}{\LeanLink{LTIntRelease/Chapter01/Section02.lean\#L32}{aggregate\_\allowbreak{}properties}}%
\LeanDef{16}{theorem}{\LeanLink{LTIntRelease/Chapter01/Section02.lean\#L70}{measure\_\allowbreak{}representation}}%
\LeanDef{17}{definition}{\LeanLink{LTIntRelease/Chapter01/Section02/Definitions.lean\#L131}{mergeHeads}, \LeanLink{LTIntRelease/Chapter01/Section02/Definitions.lean\#L134}{mergedOutput}, \LeanLink{LTIntRelease/Chapter01/Section02/Definitions.lean\#L139}{outputProjection} \LeanRow{17}{and 4 more}}%
\LeanDef{19}{definition}{\LeanLink{LTIntRelease/Chapter01/Section02/Definitions.lean\#L191}{normMap}, \LeanLink{LTIntRelease/Chapter01/Section02/Definitions.lean\#L195}{centeringMatrix}, \LeanLink{LTIntRelease/Chapter01/Section02/Definitions.lean\#L199}{centering} \LeanRow{19}{and 2 more}}%
\LeanDef{21}{theorem}{\LeanLink{LTIntRelease/Chapter01/Section02.lean\#L154}{bos\_\allowbreak{}signal}}%
\LeanDef{22}{definition}{\LeanLink{LTIntRelease/Chapter01/Section03/Definitions.lean\#L30}{changedStep}, \LeanLink{LTIntRelease/Chapter01/Section03/Definitions.lean\#L35}{changedDomain}}%
\LeanDef{24}{definition}{\LeanLink{LTIntRelease/Support/LTabs/A02/Coordinates.lean\#L60}{BiCausal}, \LeanLink{LTIntRelease/Support/LTabs/A02/Coordinates.lean\#L98}{PrefixCompatible}}%
\LeanDef{25}{definition}{\LeanLink{LTIntRelease/Chapter01/Section03/Definitions.lean\#L61}{reparamStep}, \LeanLink{LTIntRelease/Chapter01/Section03/Definitions.lean\#L66}{reparamDomain}, \LeanLink{LTIntRelease/Chapter01/Section03/Definitions.lean\#L72}{DomainOver}, \LeanLink{LTIntRelease/Support/LTabs/A02/Reparam.lean\#L17}{Reparam}}%
\LeanDef{26}{definition}{\LeanLink{LTIntRelease/Chapter01/Section03/Definitions.lean\#L84}{transportedNormFn}, \LeanLink{LTIntRelease/Chapter01/Section03/Definitions.lean\#L88}{transportedDistance}, \LeanLink{LTIntRelease/Chapter01/Section03/Definitions.lean\#L95}{reparamDistance}}%
\LeanDef{27}{definition}{\LeanLink{LTIntRelease/Chapter01/Section03/Definitions.lean\#L107}{observation}, \LeanLink{LTIntRelease/Chapter01/Section03/Definitions.lean\#L113}{IsSymmetry}, \LeanLink{LTIntRelease/Chapter01/Section03/Definitions.lean\#L118}{ActionPreserves}}%
\LeanDef{29}{definition}{\LeanLink{LTIntRelease/Chapter01/Section03/Definitions.lean\#L129}{orbitSet}, \LeanLink{LTIntRelease/Chapter01/Section03/Definitions.lean\#L132}{stabilizerSet}, \LeanLink{LTIntRelease/Chapter01/Section03/Definitions.lean\#L135}{fiberSet}}%
\LeanDef{31}{definition}{\LeanLink{LTIntRelease/Chapter01/Section03/Definitions.lean\#L149}{neutralDirections}, \LeanLink{LTIntRelease/Chapter01/Section03/Definitions.lean\#L156}{orbitMap}, \LeanLink{LTIntRelease/Chapter01/Section03/Definitions.lean\#L164}{orbitalDirections} \LeanRow{31}{and 2 more}}%
\LeanDef{33}{theorem}{\LeanLink{LTIntRelease/Chapter01/Section03.lean\#L38}{exact\_\allowbreak{}and\_\allowbreak{}infinitesimal\_\allowbreak{}neutrality}}%
\LeanDef{34}{definition}{\LeanLink{LTIntRelease/Chapter01/Section03/Definitions.lean\#L209}{CoordinateAgreementInstances}, \LeanLink{LTIntRelease/Chapter01/Section03/Definitions.lean\#L228}{CoordinateAgreementFamilies}, \LeanLink{LTIntRelease/Chapter01/Section03/Definitions.lean\#L279}{CausalAgreementInstances} \LeanRow{34}{and 9 more}}%
\LeanDef{35}{theorem}{\LeanLink{LTIntRelease/Chapter01/Section03.lean\#L101}{compatible\_\allowbreak{}action\_\allowbreak{}on\_\allowbreak{}computation}}%
\LeanDef{36}{theorem}{\LeanLink{LTIntRelease/Chapter01/Section03.lean\#L150}{residual\_\allowbreak{}addition}}%
\LeanDef{37}{theorem}{\LeanLink{LTIntRelease/Chapter01/Section03.lean\#L165}{rms\_\allowbreak{}exact\_\allowbreak{}pairs}}%
\LeanDef{38}{theorem}{\LeanLink{LTIntRelease/Chapter01/Section03.lean\#L187}{ln\_\allowbreak{}exact\_\allowbreak{}pairs}}%
\LeanDef{39}{theorem}{\LeanLink{LTIntRelease/Chapter01/Section03.lean\#L222}{attention\_\allowbreak{}symmetries}}%
\LeanDef{40}{definition}{\LeanLink{LTIntRelease/Chapter01/Section03/Definitions.lean\#L401}{trajectory}, \LeanLink{LTIntRelease/Chapter01/Section03/Definitions.lean\#L407}{IsAdmissibleTrajectory}, \LeanLink{LTIntRelease/Chapter01/Section03/Definitions.lean\#L414}{IsAttained}}%
\LeanDef{41}{definition}{\LeanLink{LTIntRelease/Support/LTabs/A01/Algebra.lean\#L582}{CausalBridgeOn}}%
\LeanDef{43}{definition}{\LeanLink{LTIntRelease/Support/LTabs/A01/Algebra.lean\#L367}{diagramDefect}, \LeanLink{LTIntRelease/Chapter01/Section03/Definitions.lean\#L441}{defectDomain}}%
\LeanDef{44}{theorem}{\LeanLink{LTIntRelease/Chapter01/Section03.lean\#L258}{commutativity\_\allowbreak{}of\_\allowbreak{}consistent\_\allowbreak{}computations}}%
\LeanDef{45}{definition}{\LeanLink{LTIntRelease/Support/LTabs/A01/Differential.lean\#L19}{jacobianState}, \LeanLink{LTIntRelease/Support/LTabs/A01/Differential.lean\#L24}{jacobianParam}, \LeanLink{LTIntRelease/Support/LTabs/A01/Differential.lean\#L30}{derivativeBlock}}%
\LeanDef{46}{theorem}{\LeanLink{LTIntRelease/Chapter01/Section04.lean\#L34}{causal\_\allowbreak{}derivative}}%
\LeanDef{47}{theorem}{\LeanLink{LTIntRelease/Chapter01/Section04.lean\#L79}{multilayer\_\allowbreak{}derivative}}%
\LeanDef{48}{theorem}{\LeanLink{LTIntRelease/Chapter01/Section04.lean\#L144}{path\_\allowbreak{}decomposition}}%
\LeanDef{49}{definition}{\LeanLink{LTIntRelease/Chapter01/Section04/Definitions.lean\#L72}{meanJacobian}}%
\LeanDef{50}{theorem}{\LeanLink{LTIntRelease/Chapter01/Section04.lean\#L201}{exact\_\allowbreak{}transport}}%
\LeanDef{51}{theorem}{\LeanLink{LTIntRelease/Chapter01/Section04.lean\#L259}{joint\_\allowbreak{}deviation}}%
\LeanDef{53}{definition}{\LeanLink{LTIntRelease/Chapter01/Section04/Definitions.lean\#L101}{mixedDifference}}%
\LeanDef{55}{theorem}{\LeanLink{LTIntRelease/Chapter01/Section04.lean\#L317}{interaction\_\allowbreak{}integral}}%
\LeanDef{56}{theorem}{\LeanLink{LTIntRelease/Chapter01/Section04.lean\#L380}{aggregate\_\allowbreak{}difference}}%
\LeanDef{57}{theorem}{\LeanLink{LTIntRelease/Chapter01/Section04.lean\#L425}{attention\_\allowbreak{}differential}}%
\LeanDef{58}{theorem}{\LeanLink{LTIntRelease/Chapter01/Section04.lean\#L471}{projection\_\allowbreak{}difference}}%
\LeanDef{59}{theorem}{\LeanLink{LTIntRelease/Chapter01/Section04.lean\#L538}{shared\_\allowbreak{}differential}}%
\LeanDef{60}{definition}{\LeanLink{LTIntRelease/Chapter01/Section05/Definitions.lean\#L22}{Mechanism}, \LeanLink{LTIntRelease/Chapter01/Section05/Definitions.lean\#L30}{MechType}, \LeanLink{LTIntRelease/Chapter01/Section05/Definitions.lean\#L34}{MechIntervention} \LeanRow{60}{and 4 more}}%
\LeanDef{62}{theorem}{\LeanLink{LTIntRelease/Chapter01/Section05.lean\#L23}{composition\_\allowbreak{}of\_\allowbreak{}interventions}}%
\LeanDef{63}{definition}{\LeanLink{LTIntRelease/Support/LTabs/A06/Operations.lean\#L62}{assignSlot}, \LeanLink{LTIntRelease/Chapter01/Section05/Definitions.lean\#L63}{wordResult}}%
\LeanDef{64}{theorem}{\LeanLink{LTIntRelease/Chapter01/Section05.lean\#L54}{independent\_\allowbreak{}assignments\_\allowbreak{}and\_\allowbreak{}order}}%
\LeanDef{65}{definition}{\LeanLink{LTIntRelease/Support/LTabs/A06/Operations.lean\#L101}{gateSum}}%
\LeanDef{66}{theorem}{\LeanLink{LTIntRelease/Chapter01/Section05.lean\#L110}{exact\_\allowbreak{}effect\_\allowbreak{}of\_\allowbreak{}switching\_\allowbreak{}off}}%
\LeanDef{67}{definition}{\LeanLink{LTIntRelease/Chapter01/Section05/Definitions.lean\#L96}{ConfigurationSystem}, \LeanLink{LTIntRelease/Chapter01/Section05/Definitions.lean\#L111}{mechanism}, \LeanLink{LTIntRelease/Chapter01/Section05/Definitions.lean\#L117}{configFunction}, \LeanLink{LTIntRelease/Chapter01/Section05/Definitions.lean\#L123}{fullFunction}}%
\LeanDef{68}{definition}{\LeanLink{LTIntRelease/Chapter01/Section05/Definitions.lean\#L133}{interactionCoefficient}}%
\LeanDef{69}{theorem}{\LeanLink{LTIntRelease/Chapter01/Section05.lean\#L158}{finite\_\allowbreak{}inversion\_\allowbreak{}and\_\allowbreak{}additivity}}%
\LeanDef{70}{definition}{\LeanLink{LTIntRelease/Support/LTabs/A09/Operations.lean\#L12}{transport}}%
\LeanDef{71}{theorem}{\LeanLink{LTIntRelease/Chapter01/Section05.lean\#L193}{transport\_\allowbreak{}of\_\allowbreak{}a\_\allowbreak{}composition}}%
\LeanDef{72}{definition}{\LeanLink{LTIntRelease/Chapter01/Section05/Definitions.lean\#L150}{ConfigurationObservation}, \LeanLink{LTIntRelease/Chapter01/Section05/Definitions.lean\#L166}{value}}%
\LeanDef{73}{definition}{\LeanLink{LTIntRelease/Chapter01/Section05/Definitions.lean\#L178}{satisfying}, \LeanLink{LTIntRelease/Chapter01/Section05/Definitions.lean\#L184}{minimalCardinality}, \LeanLink{LTIntRelease/Chapter01/Section05/Definitions.lean\#L190}{IsMinimalByCardinality} \LeanRow{73}{and 2 more}}%
\LeanDef{75}{theorem}{\LeanLink{LTIntRelease/Chapter01/Section05.lean\#L242}{invariance\_\allowbreak{}of\_\allowbreak{}configuration\_\allowbreak{}characteristic}}%
\LeanDef{76}{theorem}{\LeanLink{LTIntRelease/Chapter01/Section05.lean\#L299}{transport\_\allowbreak{}of\_\allowbreak{}constants\_\allowbreak{}and\_\allowbreak{}projections}}%
\LeanDef{77}{theorem}{\LeanLink{LTIntRelease/Chapter01/Section05.lean\#L327}{transport\_\allowbreak{}of\_\allowbreak{}the\_\allowbreak{}mean\_\allowbreak{}ablation}}%
\LeanDef{78}{theorem}{\LeanLink{LTIntRelease/Chapter01/Section05.lean\#L363}{transport\_\allowbreak{}of\_\allowbreak{}the\_\allowbreak{}joint\_\allowbreak{}law}}%
\LeanDef{79}{definition}{\LeanLink{LTIntRelease/Chapter01/Section06/Definitions.lean\#L38}{DecodingInterface}}%
\LeanDef{80}{definition}{\LeanLink{LTIntRelease/Support/LTabs/A07/Core.lean\#L12}{Greedy}, \LeanLink{LTIntRelease/Support/LTabs/A07/Core.lean\#L18}{strictRegion}, \LeanLink{LTIntRelease/Support/LTabs/A07/Core.lean\#L29}{pointKernel}}%
\LeanDef{81}{definition}{\LeanLink{LTIntRelease/Chapter01/Section06/Definitions.lean\#L59}{MeasurableKernel}}%
\LeanDef{82}{definition}{\LeanLink{LTIntRelease/Support/LTabs/A07/Core.lean\#L167}{margin}, \LeanLink{LTIntRelease/Support/LTabs/A07/Core.lean\#L180}{competitors}, \LeanLink{LTIntRelease/Support/LTabs/A07/Core.lean\#L184}{minMargin}}%
\LeanDef{83}{theorem}{\LeanLink{LTIntRelease/Chapter01/Section06.lean\#L38}{margin\_\allowbreak{}change}}%
\LeanDef{84}{definition}{\LeanLink{LTIntRelease/Support/LTabs/A07/Decoders.lean\#L104}{softmaxT}}%
\LeanDef{86}{theorem}{\LeanLink{LTIntRelease/Chapter01/Section06.lean\#L93}{unique\_\allowbreak{}max\_\allowbreak{}stable}}%
\LeanDef{87}{definition}{\LeanLink{LTIntRelease/Chapter01/Section06/Definitions.lean\#L77}{JointRecord}, \LeanLink{LTIntRelease/Chapter01/Section06/Definitions.lean\#L111}{W}, \LeanLink{LTIntRelease/Chapter01/Section06/Definitions.lean\#L118}{law} \LeanRow{87}{and 4 more}}%
\LeanDef{88}{definition}{\LeanLink{LTIntRelease/Chapter01/Section06/Definitions.lean\#L206}{FiniteProtocol}, \LeanLink{LTIntRelease/Chapter05/Section07/Definitions.lean\#L91}{T}}%
\LeanDef{89}{theorem}{\LeanLink{LTIntRelease/Chapter01/Section06.lean\#L182}{joint\_\allowbreak{}measure}}%
\LeanDef{90}{theorem}{\LeanLink{LTIntRelease/Chapter01/Section06.lean\#L260}{conditional\_\allowbreak{}after\_\allowbreak{}prefix}}%
\LeanDef{91}{definition}{\LeanLink{LTIntRelease/Chapter01/Section06/Definitions.lean\#L288}{tvDist}, \LeanLink{LTIntRelease/Chapter01/Section06/Definitions.lean\#L293}{relEntropy}}%
\LeanDef{92}{theorem}{\LeanLink{LTIntRelease/Chapter01/Section06.lean\#L375}{tv\_\allowbreak{}stepwise}}%
\LeanDef{93}{theorem}{\LeanLink{LTIntRelease/Chapter01/Section06.lean\#L433}{relEntropy\_\allowbreak{}stepwise}}%
\LeanDef{94}{definition}{\LeanLink{LTIntRelease/Chapter01/Section06/Definitions.lean\#L327}{WorkingState}, \LeanLink{LTIntRelease/Chapter01/Section06/Definitions.lean\#L330}{WorkingSequence}, \LeanLink{LTIntRelease/Chapter01/Section06/Definitions.lean\#L334}{workingNorm} \LeanRow{94}{and 17 more}}%
\LeanDef{95}{definition}{\LeanLink{LTIntRelease/Chapter01/Section06/Definitions.lean\#L412}{IsInitialization}, \LeanLink{LTIntRelease/Chapter01/Section06/Definitions.lean\#L417}{StartOnlyAtZero}, \LeanLink{LTIntRelease/Chapter01/Section06/Definitions.lean\#L423}{causalAggregation} \LeanRow{95}{and 14 more}}%
\LeanDef{96}{theorem}{\LeanLink{LTIntRelease/Chapter01/Section06.lean\#L576}{finite\_\allowbreak{}interpolation}}%
\LeanDef{97}{theorem}{\LeanLink{LTIntRelease/Chapter01/Section06.lean\#L654}{realization\_\allowbreak{}bridge}}%
\LeanDef{98}{definition}{\LeanLink{LTIntRelease/Chapter02/Section01/Definitions.lean\#L20}{Vocabulary}, \LeanLink{LTIntRelease/Chapter02/Section01/Definitions.lean\#L110}{LangSignature}, \LeanLink{LTIntRelease/Chapter02/Section01/Definitions.lean\#L130}{C} \LeanRow{98}{and 3 more}}%
\LeanDef{99}{definition}{\LeanLink{LTIntRelease/Chapter02/Section01/Definitions.lean\#L41}{RawConfig}, \LeanLink{LTIntRelease/Chapter02/Section01/Definitions.lean\#L65}{externalInterface}, \LeanLink{LTIntRelease/Chapter02/Section01/Definitions.lean\#L72}{BondEnd} \LeanRow{99}{and 4 more}}%
\LeanDef{101}{definition}{\LeanLink{LTIntRelease/Chapter02/Section02/Definitions.lean\#L21}{SchemeExpr}, \LeanLink{LTIntRelease/Chapter02/Section02/Definitions.lean\#L33}{Valuation}, \LeanLink{LTIntRelease/Chapter02/Section02/Definitions.lean\#L38}{eval} \LeanRow{101}{and 7 more}}%
\LeanDef{103}{definition}{\LeanLink{LTIntRelease/Chapter02/Section02/Definitions.lean\#L104}{InvariantUnder}}%
\LeanDef{105}{definition}{\LeanLink{LTIntRelease/Chapter02/Section02/Definitions.lean\#L116}{toScheme}, \LeanLink{LTIntRelease/Chapter02/Core/Patterns.lean\#L69}{graph}, \LeanLink{LTIntRelease/Chapter02/Core/Patterns.lean\#L74}{instances}}%
\LeanDef{107}{theorem}{\LeanLink{LTIntRelease/Chapter02/Section02.lean\#L31}{joint\_\allowbreak{}substitution}}%
\LeanDef{109}{definition}{\LeanLink{LTIntRelease/Chapter02/Section03/Definitions.lean\#L21}{jointDomain}, \LeanLink{LTIntRelease/Support/Literature/ModernDenseDecoder.lean\#L258}{D}, \LeanLink{LTIntRelease/Chapter02/Section03/Definitions.lean\#L27}{compositionInstances} \LeanRow{109}{and 12 more}}%
\LeanDef{111}{definition}{\LeanLink{LTIntRelease/Chapter02/Section03/Definitions.lean\#L231}{specialize}, \LeanLink{LTIntRelease/Chapter02/Section03/Definitions.lean\#L237}{IsAbstraction}}%
\LeanDef{112}{theorem}{\LeanLink{LTIntRelease/Chapter02/Section03.lean\#L30}{joint\_\allowbreak{}composition}}%
\LeanDef{113}{definition}{\LeanLink{LTIntRelease/Chapter02/Section03/Definitions.lean\#L287}{RelBlock}, \LeanLink{LTIntRelease/Chapter02/Section03/Definitions.lean\#L253}{jointRelation}, \LeanLink{LTIntRelease/Chapter06/Section08/Definitions.lean\#L43}{J} \LeanRow{113}{and 7 more}}%
\LeanDef{114}{theorem}{\LeanLink{LTIntRelease/Chapter02/Section03.lean\#L57}{exact\_\allowbreak{}projection}}%
\LeanDef{115}{theorem}{\LeanLink{LTIntRelease/Chapter02/Section03.lean\#L82}{interface\_\allowbreak{}sufficiency}}%
\LeanDef{117}{theorem}{\LeanLink{LTIntRelease/Chapter02/Section03.lean\#L104}{variable\_\allowbreak{}elimination}}%
\LeanDef{118}{theorem}{\LeanLink{LTIntRelease/Chapter02/Section03.lean\#L124}{block\_\allowbreak{}marginal}}%
\LeanDef{120}{definition}{\LeanLink{LTIntRelease/Chapter02/Core/Patterns.lean\#L166}{Level}, \LeanLink{LTIntRelease/Chapter02/Core/Patterns.lean\#L191}{Generated}}%
\LeanDef{122}{theorem}{\LeanLink{LTIntRelease/Chapter02/Section04.lean\#L24}{closure\_\allowbreak{}and\_\allowbreak{}induction}}%
\LeanDef{123}{definition}{\LeanLink{LTIntRelease/Chapter02/Section04/Definitions.lean\#L31}{TermGraph}, \LeanLink{LTIntRelease/Chapter02/Section04/Definitions.lean\#L51}{edge}, \LeanLink{LTIntRelease/Chapter02/Section04/Definitions.lean\#L56}{IsRoot} \LeanRow{123}{and 3 more}}%
\LeanDef{125}{theorem}{\LeanLink{LTIntRelease/Chapter02/Section04.lean\#L48}{order\_\allowbreak{}and\_\allowbreak{}rank}}%
\LeanDef{126}{definition}{\LeanLink{LTIntRelease/Chapter02/Section04/Definitions.lean\#L91}{order}, \LeanLink{LTIntRelease/Chapter02/Section04/Definitions.lean\#L82}{IsRank}, \LeanLink{LTIntRelease/Chapter02/Section04/Lemmas.lean\#L84}{order\_\allowbreak{}isRank} \LeanRow{126}{and 5 more}}%
\LeanDef{128}{definition}{\LeanLink{LTIntRelease/Chapter02/Section05/Definitions.lean\#L23}{ExpressionSystem}, \LeanLink{LTIntRelease/Chapter08/Section06/Definitions.lean\#L98}{y}, \LeanLink{LTIntRelease/Chapter02/Section05/Definitions.lean\#L55}{Compositional} \LeanRow{128}{and 2 more}}%
\LeanDef{130}{definition}{\LeanLink{LTIntRelease/Chapter02/Section05/Definitions.lean\#L76}{L}, \LeanLink{LTIntRelease/Chapter02/Section05/Definitions.lean\#L81}{WeaklyExpressible}, \LeanLink{LTIntRelease/Chapter02/Section05/Definitions.lean\#L86}{UnambiguouslyExpressible}}%
\LeanDef{132}{definition}{\LeanLink{LTIntRelease/Chapter02/Section05/Definitions.lean\#L99}{AssertionData}, \LeanLink{LTIntRelease/Chapter02/Section05/Definitions.lean\#L121}{complete}, \LeanLink{LTIntRelease/Chapter02/Section05/Definitions.lean\#L128}{unconditional}}%
\LeanDef{134}{definition}{\LeanLink{LTIntRelease/Chapter02/Section06/Definitions.lean\#L30}{ClosedExpr}, \LeanLink{LTIntRelease/Chapter02/Section06/Definitions.lean\#L50}{HoleExpr}, \LeanLink{LTIntRelease/Chapter02/Section06/Definitions.lean\#L68}{eval} \LeanRow{134}{and 7 more}}%
\LeanDef{136}{definition}{\LeanLink{LTIntRelease/Chapter02/Core/Observation.lean\#L175}{StrongCongruence}, \LeanLink{LTIntRelease/Chapter02/Section06/Definitions.lean\#L92}{ContainedInKernel}}%
\LeanDef{137}{theorem}{\LeanLink{LTIntRelease/Chapter02/Section06.lean\#L31}{greatest\_\allowbreak{}strong\_\allowbreak{}observational\_\allowbreak{}congruence}}%
\LeanDef{138}{theorem}{\LeanLink{LTIntRelease/Chapter02/Section06.lean\#L61}{universal\_\allowbreak{}property\_\allowbreak{}sufficient\_\allowbreak{}abstraction}}%
\LeanDef{139}{theorem}{\LeanLink{LTIntRelease/Chapter02/Section06.lean\#L89}{refinement\_\allowbreak{}of\_\allowbreak{}observations}}%
\LeanDef{140}{definition}{\LeanLink{LTIntRelease/Chapter02/Revised/Graded.lean\#L26}{IsContextN}, \LeanLink{LTIntRelease/Chapter02/Revised/Graded.lean\#L88}{GradedRec}}%
\LeanDef{143}{theorem}{\LeanLink{LTIntRelease/Chapter02/Section07.lean\#L23}{characterization\_\allowbreak{}by\_\allowbreak{}depth}}%
\LeanDef{144}{theorem}{\LeanLink{LTIntRelease/Chapter02/Section07.lean\#L39}{transfer\_\allowbreak{}of\_\allowbreak{}k\_\allowbreak{}equivalence}}%
\LeanDef{145}{theorem}{\LeanLink{LTIntRelease/Chapter02/Section07.lean\#L59}{stabilization\_\allowbreak{}exact\_\allowbreak{}depth\_\allowbreak{}bound}}%
\LeanDef{146}{definition}{\LeanLink{LTIntRelease/Chapter02/Section07/Definitions.lean\#L37}{ExprContextSystem}, \LeanLink{LTIntRelease/Chapter02/Section07/Definitions.lean\#L44}{Equiv}, \LeanLink{LTIntRelease/Chapter02/Revised/Graded.lean\#L425}{ContextSystem} \LeanRow{146}{and 2 more}}%
\LeanDef{147}{theorem}{\LeanLink{LTIntRelease/Chapter02/Section07.lean\#L124}{finite\_\allowbreak{}criterion\_\allowbreak{}of\_\allowbreak{}sufficiency}}%
\LeanDef{148}{theorem}{\LeanLink{LTIntRelease/Chapter02/Section07.lean\#L162}{finite\_\allowbreak{}separating\_\allowbreak{}subsystem}}%
\LeanDef{149}{definition}{\LeanLink{LTIntRelease/Chapter02/Section07/Definitions.lean\#L80}{quotientSignature}, \LeanLink{LTIntRelease/Chapter02/Section07/Definitions.lean\#L94}{coveredPart}, \LeanLink{LTIntRelease/Chapter02/Section06/Definitions.lean\#L113}{classObs} \LeanRow{149}{and 2 more}}%
\LeanDef{151}{definition}{\LeanLink{LTIntRelease/Chapter02/Section07/Definitions.lean\#L105}{SemanticUnit}, \LeanLink{LTIntRelease/Chapter02/Section07/Definitions.lean\#L115}{valueOf}, \LeanLink{LTIntRelease/Chapter02/Section07/Definitions.lean\#L119}{expressedUnit}, \LeanLink{LTIntRelease/Chapter02/Section07/Definitions.lean\#L123}{Expresses}}%
\LeanDef{153}{theorem}{\LeanLink{LTIntRelease/Chapter02/Section07.lean\#L199}{passage\_\allowbreak{}parse\_\allowbreak{}to\_\allowbreak{}unit\_\allowbreak{}value}}%
\LeanDef{154}{definition}{\LeanLink{LTIntRelease/Chapter02/Section08/Definitions.lean\#L15}{SemanticOperation}, \LeanLink{LTIntRelease/Chapter02/Section08/Definitions.lean\#L22}{TruthData}, \LeanLink{LTIntRelease/Chapter02/Section08/Definitions.lean\#L30}{PremisesTrue} \LeanRow{154}{and 3 more}}%
\LeanDef{155}{theorem}{\LeanLink{LTIntRelease/Chapter02/Section08.lean\#L19}{composition\_\allowbreak{}of\_\allowbreak{}relations}}%
\LeanDef{157}{definition}{\LeanLink{LTIntRelease/Chapter02/Section08/Definitions.lean\#L78}{RelationExprs}, \LeanLink{LTIntRelease/Chapter02/Section08/Definitions.lean\#L96}{LawDescription}, \LeanLink{LTIntRelease/Chapter02/Section08/Definitions.lean\#L108}{IsTrue}}%
\LeanDef{159}{definition}{\LeanLink{LTIntRelease/Chapter02/Section09/Definitions.lean\#L19}{IsText}, \LeanLink{LTIntRelease/Chapter02/Section09/Definitions.lean\#L24}{Text}, \LeanLink{LTIntRelease/Chapter02/Section09/Definitions.lean\#L36}{FiniteLanguage}}%
\LeanDef{161}{definition}{\LeanLink{LTIntRelease/Chapter02/Section09/Definitions.lean\#L80}{cyl}, \LeanLink{LTIntRelease/Chapter02/Section09/Definitions.lean\#L84}{P}, \LeanLink{LTIntRelease/Chapter02/Section09/Definitions.lean\#L88}{cont} \LeanRow{161}{and 3 more}}%
\LeanDef{163}{definition}{\LeanLink{LTIntRelease/Chapter02/Section09/Definitions.lean\#L110}{ObsHierarchy}, \LeanLink{LTIntRelease/Chapter02/Section09/Definitions.lean\#L130}{levelLaw}, \LeanLink{LTIntRelease/Chapter05/Section03/Definitions.lean\#L111}{IsObservationHierarchy}}%
\LeanDef{165}{definition}{\LeanLink{LTIntRelease/Chapter02/Section09/Definitions.lean\#L139}{jointMass}, \LeanLink{LTIntRelease/Chapter02/Section09/Definitions.lean\#L145}{jointDist}}%
\LeanDef{167}{theorem}{\LeanLink{LTIntRelease/Chapter02/Section09.lean\#L37}{refinement\_\allowbreak{}law}}%
\LeanDef{168}{definition}{\LeanLink{LTIntRelease/Chapter02/Section10/Definitions.lean\#L22}{FactorSystem}, \LeanLink{LTIntRelease/Chapter02/Section10/Definitions.lean\#L46}{$\Psi$}, \LeanLink{LTIntRelease/Chapter02/Section10/Definitions.lean\#L49}{blockVars} \LeanRow{168}{and 4 more}}%
\LeanDef{170}{theorem}{\LeanLink{LTIntRelease/Chapter02/Section10.lean\#L26}{factorization\_\allowbreak{}through\_\allowbreak{}block\_\allowbreak{}mass}}%
\LeanDef{171}{theorem}{\LeanLink{LTIntRelease/Chapter02/Section10.lean\#L59}{composition\_\allowbreak{}of\_\allowbreak{}blocks}}%
\LeanDef{172}{definition}{\LeanLink{LTIntRelease/Chapter02/Section10/Definitions.lean\#L87}{FragmentKernel}, \LeanLink{LTIntRelease/Chapter02/Section10/Definitions.lean\#L98}{operator}, \LeanLink{LTIntRelease/Chapter02/Section10/Definitions.lean\#L115}{ProjRel} \LeanRow{172}{and 3 more}}%
\LeanDef{174}{theorem}{\LeanLink{LTIntRelease/Chapter02/Section10.lean\#L109}{fragment\_\allowbreak{}operators}}%
\LeanDef{175}{definition}{\LeanLink{LTIntRelease/Chapter02/Section10/Definitions.lean\#L146}{detKernel}, \LeanLink{LTIntRelease/Chapter02/Section10/Definitions.lean\#L150}{massAction}, \LeanLink{LTIntRelease/Chapter02/Section10/Definitions.lean\#L155}{strictExt}}%
\LeanDef{177}{theorem}{\LeanLink{LTIntRelease/Chapter02/Section10.lean\#L148}{linear\_\allowbreak{}form\_\allowbreak{}of\_\allowbreak{}constructors}}%
\LeanDef{178}{definition}{\LeanLink{LTIntRelease/Chapter02/Section10/Definitions.lean\#L175}{MassOp}, \LeanLink{LTIntRelease/Chapter02/Section10/Definitions.lean\#L215}{massSignature}, \LeanLink{LTIntRelease/Chapter02/Section10/Definitions.lean\#L223}{ClosedVal} \LeanRow{178}{and 6 more}}%
\LeanDef{179}{theorem}{\LeanLink{LTIntRelease/Chapter02/Section10.lean\#L250}{mass\_\allowbreak{}algebra\_\allowbreak{}congruence}}%
\LeanDef{180}{theorem}{\LeanLink{LTIntRelease/Chapter02/Section10.lean\#L284}{mass\_\allowbreak{}composition\_\allowbreak{}invariant\_\allowbreak{}on\_\allowbreak{}quotient}}%
\LeanDef{181}{theorem}{\LeanLink{LTIntRelease/Chapter02/Section11.lean\#L20}{fragment\_\allowbreak{}operator\_\allowbreak{}identification}}%
\LeanDef{182}{definition}{\LeanLink{LTIntRelease/Chapter02/Section11/Definitions.lean\#L24}{PredictiveSetting}, \LeanLink{LTIntRelease/Chapter02/Section11/Definitions.lean\#L39}{S}}%
\LeanDef{184}{theorem}{\LeanLink{LTIntRelease/Chapter02/Section11.lean\#L76}{predictive\_\allowbreak{}factor\_\allowbreak{}universal}}%
\LeanDef{185}{theorem}{\LeanLink{LTIntRelease/Chapter02/Section11.lean\#L130}{three\_\allowbreak{}equivalences}}%
\LeanDef{186}{theorem}{\LeanLink{LTIntRelease/Chapter02/Section11.lean\#L173}{linear\_\allowbreak{}identifiability\_\allowbreak{}of\_\allowbreak{}joint}}%
\LeanDef{187}{definition}{\LeanLink{LTIntRelease/Chapter02/Section12/Definitions.lean\#L27}{resMass}, \LeanLink{LTIntRelease/Chapter02/Section12/Definitions.lean\#L31}{possTypes}, \LeanLink{LTIntRelease/Chapter02/Section12/Definitions.lean\#L37}{admFill} \LeanRow{187}{and 4 more}}%
\LeanDef{190}{theorem}{\LeanLink{LTIntRelease/Chapter02/Section12.lean\#L27}{posterior\_\allowbreak{}distribution}}%
\LeanDef{191}{theorem}{\LeanLink{LTIntRelease/Chapter02/Section12.lean\#L115}{early\_\allowbreak{}recognition\_\allowbreak{}stable}}%
\LeanDef{192}{theorem}{\LeanLink{LTIntRelease/Chapter02/Section12.lean\#L135}{geometry\_\allowbreak{}of\_\allowbreak{}type\_\allowbreak{}tests}}%
\LeanDef{193}{theorem}{\LeanLink{LTIntRelease/Chapter02/Section12.lean\#L207}{late\_\allowbreak{}contrast\_\allowbreak{}lemma}}%
\LeanDef{194}{definition}{\LeanLink{LTIntRelease/Chapter02/Section09/Definitions.lean\#L84}{P}}%
\LeanDef{195}{theorem}{\LeanLink{LTIntRelease/Chapter02/Section13.lean\#L20}{prefix\_\allowbreak{}probability\_\allowbreak{}additivity}}%
\LeanDef{196}{definition}{\LeanLink{LTIntRelease/Chapter02/Section13/Definitions.lean\#L63}{SemanticHierarchy}, \LeanLink{LTIntRelease/Chapter02/Section13/Definitions.lean\#L87}{accUnit}, \LeanLink{LTIntRelease/Chapter02/Section13/Definitions.lean\#L91}{mass} \LeanRow{196}{and 4 more}}%
\LeanDef{198}{theorem}{\LeanLink{LTIntRelease/Chapter02/Section13.lean\#L47}{addition\_\allowbreak{}over\_\allowbreak{}embedding}}%
\LeanDef{199}{definition}{\LeanLink{LTIntRelease/Chapter02/Section13/Definitions.lean\#L107}{variants}, \LeanLink{LTIntRelease/Chapter02/Section13/Definitions.lean\#L111}{variantSupport}, \LeanLink{LTIntRelease/Chapter02/Section13/Definitions.lean\#L116}{ExactlyRecognized} \LeanRow{199}{and 2 more}}%
\LeanDef{200}{theorem}{\LeanLink{LTIntRelease/Chapter02/Section13.lean\#L73}{narrowing\_\allowbreak{}of\_\allowbreak{}variants}}%
\LeanDef{201}{theorem}{\LeanLink{LTIntRelease/Chapter02/Section13.lean\#L106}{next\_\allowbreak{}symbol\_\allowbreak{}mixture}}%
\LeanDef{202}{definition}{\LeanLink{LTIntRelease/Chapter02/Section13/Definitions.lean\#L138}{AugmentedTerminal}, \LeanLink{LTIntRelease/Chapter02/Section13/Definitions.lean\#L142}{IsCompleteContinuation}, \LeanLink{LTIntRelease/Chapter02/Section13/Definitions.lean\#L164}{completeContinuations} \LeanRow{202}{and 10 more}}%
\LeanDef{203}{theorem}{\LeanLink{LTIntRelease/Chapter02/Section14.lean\#L19}{observation\_\allowbreak{}class\_\allowbreak{}stability}}%
\LeanDef{204}{definition}{\LeanLink{LTIntRelease/Chapter02/Section15/Definitions.lean\#L33}{FactorSetting}, \LeanLink{LTIntRelease/Chapter02/Section15/Definitions.lean\#L87}{centeredSpace}, \LeanLink{LTIntRelease/Chapter02/Section15/Definitions.lean\#L94}{firstRolesSpace} \LeanRow{204}{and 8 more}}%
\LeanDef{206}{theorem}{\LeanLink{LTIntRelease/Chapter02/Section15.lean\#L39}{joint\_\allowbreak{}contrasts}}%
\LeanDef{207}{definition}{\LeanLink{LTIntRelease/Chapter02/Section15/Definitions.lean\#L154}{factorCenteredSpace}, \LeanLink{LTIntRelease/Chapter02/Section15/Definitions.lean\#L170}{CorrelationImmune}}%
\LeanDef{209}{definition}{\LeanLink{LTIntRelease/Chapter02/Section15/Definitions.lean\#L205}{PrefixContextLaw}, \LeanLink{LTIntRelease/Chapter02/Section15/Definitions.lean\#L237}{relevance}, \LeanLink{LTIntRelease/Chapter02/Revised/Demand.lean\#L36}{cmi}, \LeanLink{LTIntRelease/Chapter02/Section15/Definitions.lean\#L326}{prefixContextLaw}}%
\LeanDef{211}{definition}{\LeanLink{LTIntRelease/Chapter02/Section15/Definitions.lean\#L388}{TextRealization}, \LeanLink{LTIntRelease/Chapter02/Section15/Definitions.lean\#L430}{resultClass}, \LeanLink{LTIntRelease/Chapter02/Section15/Definitions.lean\#L435}{manClass} \LeanRow{211}{and 7 more}}%
\LeanDef{212}{theorem}{\LeanLink{LTIntRelease/Chapter02/Section15.lean\#L156}{separating\_\allowbreak{}system\_\allowbreak{}of\_\allowbreak{}contexts}}%
\LeanDef{213}{definition}{\LeanLink{LTIntRelease/Chapter02/Section16/Definitions.lean\#L26}{SpeechClass}, \LeanLink{LTIntRelease/Chapter02/Section16/Definitions.lean\#L58}{T}, \LeanLink{LTIntRelease/Chapter02/Section16/Definitions.lean\#L62}{R} \LeanRow{213}{and 4 more}}%
\LeanDef{214}{definition}{\LeanLink{LTIntRelease/Chapter02/Section16/Definitions.lean\#L123}{den}, \LeanLink{LTIntRelease/Chapter02/Section16/Definitions.lean\#L88}{Cat}, \LeanLink{LTIntRelease/Chapter02/Section16/Definitions.lean\#L108}{Den} \LeanRow{214}{and 6 more}}%
\LeanDef{216}{definition}{\LeanLink{LTIntRelease/Chapter02/Section16/Definitions.lean\#L144}{SpeechGrammar}, \LeanLink{LTIntRelease/Chapter02/Section16/Definitions.lean\#L157}{RuleTree}, \LeanLink{LTIntRelease/Chapter02/Section16/Definitions.lean\#L282}{RuleLabel} \LeanRow{216}{and 23 more}}%
\LeanDef{217}{theorem}{\LeanLink{LTIntRelease/Chapter02/Section16.lean\#L31}{semantic\_\allowbreak{}correctness}}%
\LeanDef{218}{theorem}{\LeanLink{LTIntRelease/Chapter02/Section16.lean\#L65}{finiteness}}%
\LeanDef{219}{theorem}{\LeanLink{LTIntRelease/Chapter02/Section16.lean\#L101}{canonical\_\allowbreak{}expressibility}}%
\LeanDef{220}{definition}{\LeanLink{LTIntRelease/Chapter02/Section16/Definitions.lean\#L602}{propTriple}, \LeanLink{LTIntRelease/Chapter02/Section16/Definitions.lean\#L606}{propInverse}, \LeanLink{LTIntRelease/Chapter02/Section16/Definitions.lean\#L609}{IsNamedProp} \LeanRow{220}{and 9 more}}%
\LeanDef{221}{theorem}{\LeanLink{LTIntRelease/Chapter02/Section16.lean\#L127}{operations\_\allowbreak{}correct}}%
\LeanDef{235}{definition}{\LeanLink{LTIntRelease/Chapter02/Section17/Definitions.lean\#L32}{FullSignatureBound}, \LeanLink{LTIntRelease/Chapter06/Section02/Definitions.lean\#L97}{M}, \LeanLink{LTIntRelease/Chapter02/Section17/Definitions.lean\#L100}{language} \LeanRow{235}{and 6 more}}%
\LeanDef{236}{theorem}{\LeanLink{LTIntRelease/Chapter02/Section17.lean\#L35}{language\_\allowbreak{}of\_\allowbreak{}full\_\allowbreak{}signature}}%
\LeanDef{238}{definition}{\LeanLink{LTIntRelease/Chapter03/Section01/Definitions.lean\#L22}{Boundary}, \LeanLink{LTIntRelease/Chapter03/Section01/Definitions.lean\#L57}{prefixComputation}, \LeanLink{LTIntRelease/Chapter03/Section01/Definitions.lean\#L304}{prefixSteps} \LeanRow{238}{and 6 more}}%
\LeanDef{239}{definition}{\LeanLink{LTIntRelease/Chapter03/Section01/Definitions.lean\#L82}{Diagram}, \LeanLink{LTIntRelease/Chapter03/Section01/Definitions.lean\#L96}{ofComputation}, \LeanLink{LTIntRelease/Chapter03/Section01/Definitions.lean\#L137}{elementaryDiagram} \LeanRow{239}{and 7 more}}%
\LeanDef{241}{definition}{\LeanLink{LTIntRelease/Chapter03/Section01/Definitions.lean\#L217}{Representation}, \LeanLink{LTIntRelease/Chapter03/Section01/Definitions.lean\#L205}{PrefixState}, \LeanLink{LTIntRelease/Chapter03/Section01/Definitions.lean\#L226}{prefixMap} \LeanRow{241}{and 7 more}}%
\LeanDef{242}{definition}{\LeanLink{LTIntRelease/Chapter03/Section01/Definitions.lean\#L271}{TransformationClass}, \LeanLink{LTIntRelease/Chapter03/Section01/Definitions.lean\#L284}{Equivalent}, \LeanLink{LTIntRelease/Chapter03/Section01/Definitions.lean\#L288}{IsInvariant}, \LeanLink{LTIntRelease/Chapter03/Section01/Definitions.lean\#L292}{IsCompleteInvariant}}%
\LeanDef{244}{definition}{\LeanLink{LTIntRelease/Chapter03/Section02/Definitions.lean\#L31}{linearReadings}, \LeanLink{LTIntRelease/Chapter03/Section02/Definitions.lean\#L35}{affineReadings}, \LeanLink{LTIntRelease/Chapter03/Section02/Definitions.lean\#L40}{distinguishability} \LeanRow{244}{and 4 more}}%
\LeanDef{246}{theorem}{\LeanLink{LTIntRelease/Chapter03/Section02.lean\#L23}{flags\_\allowbreak{}complete}, \LeanLink{LTIntRelease/Chapter03/Section02.lean\#L59}{boundary\_\allowbreak{}linear\_\allowbreak{}flags\_\allowbreak{}iff}}%
\LeanDef{247}{definition}{\LeanLink{LTIntRelease/Chapter03/Section02/Definitions.lean\#L68}{prefixRestriction}, \LeanLink{LTIntRelease/Chapter03/Section02/Definitions.lean\#L73}{suffixKernel}, \LeanLink{LTIntRelease/Chapter03/Section02/Definitions.lean\#L79}{causalFlag} \LeanRow{247}{and 4 more}}%
\LeanDef{250}{theorem}{\LeanLink{LTIntRelease/Chapter03/Section02.lean\#L90}{algebra\_\allowbreak{}of\_\allowbreak{}distinctions}}%
\LeanDef{251}{theorem}{\LeanLink{LTIntRelease/Chapter03/Section02.lean\#L161}{reached\_\allowbreak{}bijections\_\allowbreak{}complete}}%
\LeanDef{253}{definition}{\LeanLink{LTIntRelease/Chapter03/Section03/Definitions.lean\#L24}{Reader}, \LeanLink{LTIntRelease/Chapter03/Section03/Definitions.lean\#L32}{observable}, \LeanLink{LTIntRelease/Chapter03/Section03/Definitions.lean\#L40}{IsCarried}}%
\LeanDef{254}{theorem}{\LeanLink{LTIntRelease/Chapter03/Section03.lean\#L18}{alignment\_\allowbreak{}of\_\allowbreak{}reading}}%
\LeanDef{255}{theorem}{\LeanLink{LTIntRelease/Chapter03/Section03.lean\#L38}{extend\_\allowbreak{}reading\_\allowbreak{}equiv}}%
\LeanDef{256}{theorem}{\LeanLink{LTIntRelease/Chapter03/Section03.lean\#L49}{complete\_\allowbreak{}marked\_\allowbreak{}flag\_\allowbreak{}invariant}}%
\LeanDef{257}{definition}{\LeanLink{LTIntRelease/Chapter03/Section04/Definitions.lean\#L31}{relativeSum}, \LeanLink{LTIntRelease/Chapter03/Section04/Definitions.lean\#L37}{RelativeSpace}, \LeanLink{LTIntRelease/Chapter03/Section04/Definitions.lean\#L42}{relativeTransition} \LeanRow{257}{and 4 more}}%
\LeanDef{258}{theorem}{\LeanLink{LTIntRelease/Chapter03/Section04.lean\#L28}{relative\_\allowbreak{}prefix\_\allowbreak{}quotients}}%
\LeanDef{262}{definition}{\LeanLink{LTIntRelease/Chapter03/Section04/Definitions.lean\#L102}{upperTriangularInvertible}, \LeanLink{LTIntRelease/Chapter03/Section04/Definitions.lean\#L108}{vectorFlag}, \LeanLink{LTIntRelease/Chapter03/Section04/Definitions.lean\#L115}{scalarMixing}}%
\LeanDef{263}{theorem}{\LeanLink{LTIntRelease/Chapter03/Section04.lean\#L62}{vector\_\allowbreak{}flag\_\allowbreak{}complete}}%
\LeanDef{264}{theorem}{\LeanLink{LTIntRelease/Chapter03/Section04.lean\#L74}{orthogonal\_\allowbreak{}flag\_\allowbreak{}transfer}}%
\LeanDef{265}{definition}{\LeanLink{LTIntRelease/Chapter03/Section04/Definitions.lean\#L130}{jointAction}, \LeanLink{LTIntRelease/Chapter03/Section04/Definitions.lean\#L138}{jointActionWithSupports}}%
\LeanDef{266}{theorem, with a note}{\LeanLink{LTIntRelease/Chapter03/Section04.lean\#L107}{joint\_\allowbreak{}classification}}%
\LeanDef{267}{theorem}{\LeanLink{LTIntRelease/Chapter03/Section04.lean\#L156}{affine\_\allowbreak{}rigidity}}%
\LeanDef{269}{theorem}{\LeanLink{LTIntRelease/Chapter03/Section04.lean\#L182}{causal\_\allowbreak{}shift\_\allowbreak{}group}}%
\LeanDef{270}{theorem}{\LeanLink{LTIntRelease/Chapter03/Section04.lean\#L211}{affine\_\allowbreak{}hull\_\allowbreak{}not\_\allowbreak{}universal}}%
\LeanDef{272}{definition}{\LeanLink{LTIntRelease/Chapter03/Section04/Definitions.lean\#L309}{Probes}, \LeanLink{LTIntRelease/Chapter03/Section04/Definitions.lean\#L312}{probeRow}}%
\LeanDef{273}{theorem}{\LeanLink{LTIntRelease/Chapter03/Section04.lean\#L280}{reading\_\allowbreak{}interface\_\allowbreak{}necessity}}%
\LeanDef{274}{theorem}{\LeanLink{LTIntRelease/Chapter03/Section04.lean\#L305}{causal\_\allowbreak{}saturation}}%
\LeanDef{275}{theorem}{\LeanLink{LTIntRelease/Chapter03/Section04.lean\#L318}{nested\_\allowbreak{}denominators}}%
\LeanDef{276}{theorem}{\LeanLink{LTIntRelease/Chapter03/Section05.lean\#L17}{continuous\_\allowbreak{}invariant\_\allowbreak{}not\_\allowbreak{}complete}}%
\LeanDef{278}{theorem}{\LeanLink{LTIntRelease/Chapter03/Section05.lean\#L40}{prefix\_\allowbreak{}topological\_\allowbreak{}invariant}}%
\LeanDef{279}{theorem, with a note}{\LeanLink{LTIntRelease/Chapter03/Section05.lean\#L64}{residual\_\allowbreak{}bounded\_\allowbreak{}increment}}%
\LeanDef{281}{theorem, with a note}{\LeanLink{LTIntRelease/Chapter03/Section05.lean\#L107}{residual\_\allowbreak{}invertible}}%
\LeanDef{282}{theorem}{\LeanLink{LTIntRelease/Chapter03/Section05.lean\#L137}{two\_\allowbreak{}sided\_\allowbreak{}prefix\_\allowbreak{}tree}}%
\LeanDef{283}{theorem}{\LeanLink{LTIntRelease/Chapter03/Section05.lean\#L151}{functional\_\allowbreak{}regularity\_\allowbreak{}criterion}}%
\LeanDef{284}{theorem}{\LeanLink{LTIntRelease/Chapter03/Section05.lean\#L173}{polynomial\_\allowbreak{}readings\_\allowbreak{}rigid}}%
\LeanDef{287}{definition}{\LeanLink{LTIntRelease/Chapter03/Section05/Definitions.lean\#L118}{fiberIdeal}, \LeanLink{LTIntRelease/Chapter03/Section05/Definitions.lean\#L105}{smoothPairs}}%
\LeanDef{288}{theorem}{\LeanLink{LTIntRelease/Chapter03/Section05.lean\#L193}{double\_\allowbreak{}filtration}}%
\LeanDef{289}{theorem}{\LeanLink{LTIntRelease/Chapter03/Section05.lean\#L233}{joint\_\allowbreak{}continuous\_\allowbreak{}lift}}%
\LeanDef{291}{theorem}{\LeanLink{LTIntRelease/Chapter03/Section05.lean\#L266}{actual\_\allowbreak{}integration}}%
\LeanDef{292}{definition}{\LeanLink{LTIntRelease/Chapter03/Section06/Definitions.lean\#L34}{ObservationFactors}, \LeanLink{LTIntRelease/Chapter03/Section06/Definitions.lean\#L27}{observationAlgebra}, \LeanLink{LTIntRelease/Chapter03/Section06/Definitions.lean\#L39}{fullRemainder}, \LeanLink{LTIntRelease/Chapter03/Section06/Definitions.lean\#L45}{affineRemainder}}%
\LeanDef{293}{theorem}{\LeanLink{LTIntRelease/Chapter03/Section06.lean\#L21}{quotient\_\allowbreak{}spaces\_\allowbreak{}complete}}%
\LeanDef{294}{theorem}{\LeanLink{LTIntRelease/Chapter03/Section06.lean\#L64}{contrast\_\allowbreak{}operator}}%
\LeanDef{295}{theorem}{\LeanLink{LTIntRelease/Chapter03/Section06.lean\#L100}{broad\_\allowbreak{}comparison\_\allowbreak{}limit}}%
\LeanDef{296}{theorem}{\LeanLink{LTIntRelease/Chapter03/Section06.lean\#L219}{irreversible\_\allowbreak{}collision}}%
\LeanDef{297}{theorem}{\LeanLink{LTIntRelease/Chapter03/Section06.lean\#L264}{linear\_\allowbreak{}exponential\_\allowbreak{}gap}}%
\LeanDef{298}{definition}{\LeanLink{LTIntRelease/Chapter03/Section07/Definitions.lean\#L67}{ResidualScheme}, \LeanLink{LTIntRelease/Chapter03/Section07/Definitions.lean\#L111}{ResidualDiagram}}%
\LeanDef{299}{definition}{\LeanLink{LTIntRelease/Chapter03/Section07/Definitions.lean\#L145}{Recoding}, \LeanLink{LTIntRelease/Chapter03/Section07/Definitions.lean\#L182}{Aligns}, \LeanLink{LTIntRelease/Chapter03/Section07/Definitions.lean\#L208}{Aligned}}%
\LeanDef{300}{definition}{\LeanLink{LTIntRelease/Chapter03/Section07/Definitions.lean\#L21}{normStabilizer}, \LeanLink{LTIntRelease/Chapter03/Section07/Definitions.lean\#L39}{NormContractN1}, \LeanLink{LTIntRelease/Chapter03/Section07/Definitions.lean\#L43}{NormContractN2}}%
\LeanDef{302}{theorem}{\LeanLink{LTIntRelease/Chapter03/Section07.lean\#L43}{classifiability}}%
\LeanDef{303}{theorem}{\LeanLink{LTIntRelease/Chapter03/Section07.lean\#L102}{rms\_\allowbreak{}stabilizer}}%
\LeanDef{307}{definition}{\LeanLink{LTIntRelease/Chapter04/Section01/Definitions.lean\#L23}{eqRel}, \LeanLink{LTIntRelease/Chapter04/Section01/Definitions.lean\#L27}{factorAlgebra}, \LeanLink{LTIntRelease/Chapter04/Section01/Definitions.lean\#L31}{AccessibleThrough}}%
\LeanDef{311}{definition}{\LeanLink{LTIntRelease/Chapter04/Section01/Definitions.lean\#L47}{IsCommonFactor}, \LeanLink{LTIntRelease/Chapter04/Section01/Definitions.lean\#L52}{commonSetoid}, \LeanLink{LTIntRelease/Chapter04/Section01/Definitions.lean\#L56}{CommonFactor} \LeanRow{311}{and 2 more}}%
\LeanDef{312}{theorem}{\LeanLink{LTIntRelease/Chapter04/Section01.lean\#L41}{common\_\allowbreak{}factor}}%
\LeanDef{313}{theorem}{\LeanLink{LTIntRelease/Chapter04/Section01.lean\#L86}{accessibility\_\allowbreak{}criteria}}%
\LeanDef{314}{definition}{\LeanLink{LTIntRelease/Chapter04/Section01/Definitions.lean\#L72}{probeGraph}, \LeanLink{LTIntRelease/Chapter04/Section01/Definitions.lean\#L78}{IsBasisMatrix}, \LeanLink{LTIntRelease/Chapter04/Section01/Definitions.lean\#L83}{IsRootChoice} \LeanRow{314}{and 3 more}}%
\LeanDef{315}{theorem}{\LeanLink{LTIntRelease/Chapter04/Section01.lean\#L130}{finite\_\allowbreak{}common\_\allowbreak{}factor}}%
\LeanDef{317}{theorem}{\LeanLink{LTIntRelease/Chapter04/Section01.lean\#L173}{canonicity}}%
\LeanDef{318}{definition}{\LeanLink{LTIntRelease/Chapter04/Section02/Definitions.lean\#L22}{jointObs}}%
\LeanDef{322}{definition}{\LeanLink{LTIntRelease/Chapter04/Section02/Definitions.lean\#L22}{jointObs}}%
\LeanDef{323}{theorem}{\LeanLink{LTIntRelease/Chapter04/Section02.lean\#L30}{joint\_\allowbreak{}reading}}%
\LeanDef{325}{definition}{\LeanLink{LTIntRelease/Chapter04/Section02/Definitions.lean\#L30}{SufficientFor}, \LeanLink{LTIntRelease/Chapter04/Section02/Definitions.lean\#L35}{IsCarrier}, \LeanLink{LTIntRelease/Chapter04/Section02/Definitions.lean\#L40}{IsInvariantCarrier}}%
\LeanDef{326}{theorem}{\LeanLink{LTIntRelease/Chapter04/Section02.lean\#L108}{sufficient\_\allowbreak{}carriers}}%
\LeanDef{329}{definition}{\LeanLink{LTIntRelease/Chapter04/Section02/Definitions.lean\#L51}{targetPairs}, \LeanLink{LTIntRelease/Chapter04/Section02/Definitions.lean\#L54}{separatedPairs}, \LeanLink{LTIntRelease/Chapter04/Section02/Definitions.lean\#L58}{SufficientCoalition}, \LeanLink{LTIntRelease/Chapter04/Section02/Definitions.lean\#L64}{MinimalCoalition}}%
\LeanDef{330}{theorem}{\LeanLink{LTIntRelease/Chapter04/Section02.lean\#L195}{coalitions}}%
\LeanDef{336}{definition}{\LeanLink{LTIntRelease/Chapter04/Section02/Definitions.lean\#L71}{InducesAction}, \LeanLink{LTIntRelease/Chapter04/Section02/Definitions.lean\#L77}{HasInducedAction}}%
\LeanDef{337}{theorem}{\LeanLink{LTIntRelease/Chapter04/Section02.lean\#L266}{orbit\_\allowbreak{}factor}}%
\LeanDef{343}{theorem}{\LeanLink{LTIntRelease/Chapter04/Section02.lean\#L341}{classification}}%
\LeanDef{345}{definition}{\LeanLink{LTIntRelease/Chapter04/Section03/Definitions.lean\#L18}{Saturated}, \LeanLink{LTIntRelease/Chapter04/Section03/Definitions.lean\#L26}{IsInduced}}%
\LeanDef{346}{theorem}{\LeanLink{LTIntRelease/Chapter04/Section03.lean\#L24}{partial\_\allowbreak{}operation\_\allowbreak{}descent}}%
\LeanDef{347}{theorem}{\LeanLink{LTIntRelease/Chapter04/Section03.lean\#L42}{graph\_\allowbreak{}composition\_\allowbreak{}loss}}%
\LeanDef{348}{definition}{\LeanLink{LTIntRelease/Chapter04/Section03/Definitions.lean\#L72}{overrideOn}, \LeanLink{LTIntRelease/Chapter04/Section03/Definitions.lean\#L80}{contextualFactor}}%
\LeanDef{349}{theorem}{\LeanLink{LTIntRelease/Chapter04/Section03.lean\#L137}{contextual\_\allowbreak{}factor\_\allowbreak{}coherence}}%
\LeanDef{351}{definition}{\LeanLink{LTIntRelease/Chapter02/Core/Observation.lean\#L59}{ContextEquiv}, \LeanLink{LTIntRelease/Chapter02/Core/Observation.lean\#L41}{IsContext}, \LeanLink{LTIntRelease/Chapter02/Core/Observation.lean\#L82}{contextEquiv\_\allowbreak{}setoid}, \LeanLink{LTIntRelease/Chapter04/Section03/Definitions.lean\#L94}{inducedOp}}%
\LeanDef{352}{theorem}{\LeanLink{LTIntRelease/Chapter04/Section03.lean\#L182}{strong\_\allowbreak{}contextual\_\allowbreak{}descent}}%
\LeanDef{353}{definition}{\LeanLink{LTIntRelease/Chapter05/Section01/Definitions.lean\#L56}{R}, \LeanLink{LTIntRelease/Chapter04/Section03/Definitions.lean\#L113}{rel}}%
\LeanDef{355}{theorem}{\LeanLink{LTIntRelease/Chapter04/Section03.lean\#L236}{relation\_\allowbreak{}descent}}%
\LeanDef{356}{definition}{\LeanLink{LTIntRelease/Chapter04/Section03/Definitions.lean\#L178}{refineStep}, \LeanLink{LTIntRelease/Chapter04/Section03/Definitions.lean\#L182}{refinementSeq}, \LeanLink{LTIntRelease/Chapter05/Section07/Definitions.lean\#L91}{T}}%
\LeanDef{357}{theorem}{\LeanLink{LTIntRelease/Chapter04/Section03.lean\#L271}{finite\_\allowbreak{}stable\_\allowbreak{}refinement}}%
\LeanDef{359}{theorem}{\LeanLink{LTIntRelease/Chapter04/Section03.lean\#L294}{kernel\_\allowbreak{}descent}}%
\LeanDef{363}{definition}{\LeanLink{LTIntRelease/Chapter04/Section03/Definitions.lean\#L196}{evalTransition}, \LeanLink{LTIntRelease/Chapter04/Core/RelativeCompletion.lean\#L22}{relativeFlag\_\allowbreak{}transition}}%
\LeanDef{364}{theorem}{\LeanLink{LTIntRelease/Chapter04/Section03.lean\#L359}{relative\_\allowbreak{}module\_\allowbreak{}evaluation}}%
\LeanDef{365}{definition}{\LeanLink{LTIntRelease/Chapter04/Section03/Definitions.lean\#L214}{SignGroup}, \LeanLink{LTIntRelease/Chapter04/Section03/Definitions.lean\#L217}{character}, \LeanLink{LTIntRelease/Chapter04/Section03/Definitions.lean\#L223}{projector} \LeanRow{365}{and 3 more}}%
\LeanDef{366}{theorem}{\LeanLink{LTIntRelease/Chapter04/Section03.lean\#L403}{character\_\allowbreak{}laws}}%
\LeanDef{367}{definition}{\LeanLink{LTIntRelease/Chapter04/Section04/Definitions.lean\#L21}{coordinateHull}, \LeanLink{LTIntRelease/Chapter04/Section04/Definitions.lean\#L27}{ancestralHull}, \LeanLink{LTIntRelease/Chapter04/Section04/Definitions.lean\#L33}{formationModule}}%
\LeanDef{368}{theorem}{\LeanLink{LTIntRelease/Chapter04/Section04.lean\#L36}{formation\_\allowbreak{}criterion}}%
\LeanDef{371}{definition}{\LeanLink{LTIntRelease/Chapter04/Section04/Definitions.lean\#L47}{coordSpace}, \LeanLink{LTIntRelease/Chapter04/Section04/Definitions.lean\#L61}{orderSpace}, \LeanLink{LTIntRelease/Chapter04/Section04/Definitions.lean\#L65}{relativeOrder}, \LeanLink{LTIntRelease/Chapter04/Section04/Definitions.lean\#L70}{gradedOrder}}%
\LeanDef{373}{theorem}{\LeanLink{LTIntRelease/Chapter04/Section04.lean\#L112}{exact\_\allowbreak{}relative\_\allowbreak{}order}}%
\LeanDef{375}{definition}{\LeanLink{LTIntRelease/Chapter04/Section04/Definitions.lean\#L105}{supportImage}, \LeanLink{LTIntRelease/Chapter04/Section04/Definitions.lean\#L110}{pureSupport}, \LeanLink{LTIntRelease/Chapter04/Section04/Definitions.lean\#L116}{IndepAccessible}, \LeanLink{LTIntRelease/Chapter04/Section04/Definitions.lean\#L121}{decompProj}}%
\LeanDef{376}{theorem}{\LeanLink{LTIntRelease/Chapter04/Section04.lean\#L176}{coordinate\_\allowbreak{}support\_\allowbreak{}overlap}}%
\LeanDef{378}{definition}{\LeanLink{LTIntRelease/Chapter04/Section04/Definitions.lean\#L137}{PolyGraph}, \LeanLink{LTIntRelease/Chapter04/Section04/Definitions.lean\#L165}{compositionDegree}, \LeanLink{LTIntRelease/Chapter04/Section04/Definitions.lean\#L173}{compPoly} \LeanRow{378}{and 7 more}}%
\LeanDef{379}{theorem}{\LeanLink{LTIntRelease/Chapter04/Section04.lean\#L228}{operator\_\allowbreak{}order\_\allowbreak{}laws}}%
\LeanDef{389}{definition}{\LeanLink{LTIntRelease/Chapter04/Section04/Definitions.lean\#L278}{QuadDecomp}, \LeanLink{LTIntRelease/Chapter04/Section04/Definitions.lean\#L294}{form}, \LeanLink{LTIntRelease/Chapter04/Section04/Definitions.lean\#L299}{pair}}%
\LeanDef{390}{theorem}{\LeanLink{LTIntRelease/Chapter04/Section04.lean\#L327}{quadratic\_\allowbreak{}identification}}%
\LeanDef{393}{definition}{\LeanLink{LTIntRelease/Chapter04/Section05/Definitions.lean\#L29}{klDiv}, \LeanLink{LTIntRelease/Chapter04/Section05/Definitions.lean\#L33}{mixLaw}, \LeanLink{LTIntRelease/Chapter04/Section05/Definitions.lean\#L38}{probGap}}%
\LeanDef{394}{theorem}{\LeanLink{LTIntRelease/Chapter04/Section05.lean\#L37}{gap\_\allowbreak{}preservation}}%
\LeanDef{396}{definition}{\LeanLink{LTIntRelease/Chapter04/Section05/Definitions.lean\#L78}{remainderTable}, \LeanLink{LTIntRelease/Chapter04/Section05/Definitions.lean\#L81}{relativeSpace}, \LeanLink{LTIntRelease/Chapter04/Section05/Definitions.lean\#L84}{relativeProj}}%
\LeanDef{397}{theorem}{\LeanLink{LTIntRelease/Chapter04/Section05.lean\#L77}{metric\_\allowbreak{}representation\_\allowbreak{}transport}}%
\LeanDef{398}{definition}{\LeanLink{LTIntRelease/Chapter04/Section05/Definitions.lean\#L96}{TwoSidedBound}, \LeanLink{LTIntRelease/Chapter04/Section05/Definitions.lean\#L100}{distRatio}, \LeanLink{LTIntRelease/Chapter04/Section05/Definitions.lean\#L104}{evalDist}, \LeanLink{LTIntRelease/Chapter04/Section05/Definitions.lean\#L107}{evalRatio}}%
\LeanDef{399}{theorem}{\LeanLink{LTIntRelease/Chapter04/Section05.lean\#L104}{evaluation\_\allowbreak{}stability}}%
\LeanDef{400}{definition}{\LeanLink{LTIntRelease/Chapter04/Section05/Definitions.lean\#L130}{responseMat}, \LeanLink{LTIntRelease/Chapter04/Section05/Definitions.lean\#L136}{sensitivityForm}, \LeanLink{LTIntRelease/Chapter04/Section05/Definitions.lean\#L148}{finiteSensitivity} \LeanRow{400}{and 5 more}}%
\LeanDef{401}{theorem}{\LeanLink{LTIntRelease/Chapter04/Section05.lean\#L144}{functional\_\allowbreak{}sensitivity}}%
\LeanDef{402}{definition}{\LeanLink{LTIntRelease/Chapter04/Section05/Definitions.lean\#L161}{PositiveLaw}, \LeanLink{LTIntRelease/Chapter04/Section05/Definitions.lean\#L170}{NestedObservations}, \LeanLink{LTIntRelease/Chapter04/Section05/Definitions.lean\#L177}{scoreFn} \LeanRow{402}{and 7 more}}%
\LeanDef{403}{theorem}{\LeanLink{LTIntRelease/Chapter04/Section05.lean\#L258}{fisher\_\allowbreak{}decomposition}}%
\LeanDef{404}{definition}{\LeanLink{LTIntRelease/Chapter04/Section05/Definitions.lean\#L234}{condMean}, \LeanLink{LTIntRelease/Chapter04/Section05/Definitions.lean\#L239}{fiberVariability}, \LeanLink{LTIntRelease/Chapter04/Section05/Definitions.lean\#L245}{FiberBounds}}%
\LeanDef{405}{theorem}{\LeanLink{LTIntRelease/Chapter04/Section05.lean\#L413}{fiber\_\allowbreak{}variability\_\allowbreak{}transport}}%
\LeanDef{407}{definition}{\LeanLink{LTIntRelease/Chapter04/Section05/Definitions.lean\#L260}{quotDist}, \LeanLink{LTIntRelease/Chapter04/Section05/Definitions.lean\#L268}{transport}, \LeanLink{LTIntRelease/Chapter04/Section05/Definitions.lean\#L274}{transferDefect}}%
\LeanDef{408}{theorem}{\LeanLink{LTIntRelease/Chapter04/Section05.lean\#L473}{observational\_\allowbreak{}transport}}%
\LeanDef{411}{definition}{\LeanLink{LTIntRelease/Chapter04/Section05/Definitions.lean\#L306}{AdmissibleSection}, \LeanLink{LTIntRelease/Chapter04/Section05/Definitions.lean\#L292}{sectionBound}}%
\LeanDef{412}{theorem}{\LeanLink{LTIntRelease/Chapter04/Section05.lean\#L575}{response\_\allowbreak{}estimate}}%
\LeanDef{413}{theorem}{\LeanLink{LTIntRelease/Chapter04/Section05.lean\#L601}{response\_\allowbreak{}corollary}}%
\LeanDef{414}{definition}{\LeanLink{LTIntRelease/Chapter04/Section06/Definitions.lean\#L25}{IsExtension}, \LeanLink{LTIntRelease/Chapter04/Section06/Definitions.lean\#L30}{IsTargetExtension}, \LeanLink{LTIntRelease/Chapter04/Section06/Definitions.lean\#L36}{oldRelation} \LeanRow{414}{and 3 more}}%
\LeanDef{416}{theorem}{\LeanLink{LTIntRelease/Chapter04/Section06.lean\#L39}{extension\_\allowbreak{}of\_\allowbreak{}factor\_\allowbreak{}systems}}%
\LeanDef{417}{definition}{\LeanLink{LTIntRelease/Chapter04/Section06/Definitions.lean\#L109}{vanishingIdeal}, \LeanLink{LTIntRelease/Chapter04/Section06/Definitions.lean\#L117}{vanishing}, \LeanLink{LTIntRelease/Chapter04/Section06/Definitions.lean\#L135}{naturalRemainder} \LeanRow{417}{and 2 more}}%
\LeanDef{418}{theorem}{\LeanLink{LTIntRelease/Chapter04/Section06.lean\#L148}{natural\_\allowbreak{}remainder}}%
\LeanDef{420}{definition}{\LeanLink{LTIntRelease/Chapter04/Section06/Definitions.lean\#L184}{RemovalData}, \LeanLink{LTIntRelease/Chapter04/Section06/Definitions.lean\#L196}{RemovalFamily}, \LeanLink{LTIntRelease/Chapter04/Section06/Definitions.lean\#L210}{matrix} \LeanRow{420}{and 8 more}}%
\LeanDef{421}{theorem}{\LeanLink{LTIntRelease/Chapter04/Section06.lean\#L212}{consistent\_\allowbreak{}removal}}%
\LeanDef{422}{definition}{\LeanLink{LTIntRelease/Chapter04/Section06/Definitions.lean\#L298}{transportNorm}, \LeanLink{LTIntRelease/Chapter04/Section06/Definitions.lean\#L302}{totalVariation}, \LeanLink{LTIntRelease/Chapter04/Section06/Definitions.lean\#L309}{Collapsed} \LeanRow{422}{and 8 more}}%
\LeanDef{424}{theorem, with a note}{\LeanLink{LTIntRelease/Chapter04/Section06.lean\#L282}{relative\_\allowbreak{}transport\_\allowbreak{}norm}}%
\LeanDef{425}{definition}{\LeanLink{LTIntRelease/Chapter04/Section06/Definitions.lean\#L343}{ProjectorPair}, \LeanLink{LTIntRelease/Chapter04/Section06/Definitions.lean\#L360}{d2}, \LeanLink{LTIntRelease/Chapter04/Section06/Definitions.lean\#L365}{lateMixed} \LeanRow{425}{and 3 more}}%
\LeanDef{426}{theorem}{\LeanLink{LTIntRelease/Chapter04/Section06.lean\#L331}{finite\_\allowbreak{}tangent\_\allowbreak{}mixed\_\allowbreak{}response}}%
\LeanDef{429}{definition}{\LeanLink{LTIntRelease/Chapter04/Core/Suffix.lean\#L29}{Reads}}%
\LeanDef{430}{definition}{\LeanLink{LTIntRelease/Chapter04/Section07/Definitions.lean\#L19}{overlapGraph}, \LeanLink{LTIntRelease/Chapter04/Core/Suffix.lean\#L89}{posterior}}%
\LeanDef{431}{theorem}{\LeanLink{LTIntRelease/Chapter04/Section07.lean\#L32}{extraction}}%
\LeanDef{432}{theorem}{\LeanLink{LTIntRelease/Chapter04/Section07.lean\#L64}{common\_\allowbreak{}factor\_\allowbreak{}relation}}%
\LeanDef{433}{theorem}{\LeanLink{LTIntRelease/Chapter04/Section07.lean\#L94}{finite\_\allowbreak{}record}}%
\LeanDef{434}{theorem}{\LeanLink{LTIntRelease/Chapter04/Section07.lean\#L129}{independent\_\allowbreak{}features}}%
\LeanDef{436}{definition}{\LeanLink{LTIntRelease/Chapter05/Section05/Definitions.lean\#L285}{S}, \LeanLink{LTIntRelease/Chapter04/Core/Suffix.lean\#L158}{code\_\allowbreak{}iff}}%
\LeanDef{437}{theorem}{\LeanLink{LTIntRelease/Chapter04/Section07.lean\#L187}{max\_\allowbreak{}messages}}%
\LeanDef{438}{theorem}{\LeanLink{LTIntRelease/Chapter04/Section07.lean\#L220}{table\_\allowbreak{}messages}}%
\LeanDef{440}{theorem}{\LeanLink{LTIntRelease/Chapter04/Section07.lean\#L256}{refinement\_\allowbreak{}threshold}}%
\LeanDef{442}{theorem}{\LeanLink{LTIntRelease/Chapter04/Section07.lean\#L304}{two\_\allowbreak{}messages\_\allowbreak{}one\_\allowbreak{}component}}%
\LeanDef{443}{definition}{\LeanLink{LTIntRelease/Chapter04/Section08/Definitions.lean\#L17}{OperationalData}, \LeanLink{LTIntRelease/Chapter04/Section08/Definitions.lean\#L47}{OperationalSystem}, \LeanLink{LTIntRelease/Chapter04/Section08/Definitions.lean\#L72}{IsTypedIso}}%
\LeanDef{444}{theorem}{\LeanLink{LTIntRelease/Chapter04/Section08.lean\#L27}{operational\_\allowbreak{}completeness}}%
\LeanDef{445}{theorem}{\LeanLink{LTIntRelease/Chapter04/Section08.lean\#L239}{restriction\_\allowbreak{}of\_\allowbreak{}algebra}}%
\LeanDef{446}{definition}{\LeanLink{LTIntRelease/Chapter05/Section01/Definitions.lean\#L18}{PredictionSetting}}%
\LeanDef{447}{definition}{\LeanLink{LTIntRelease/Chapter05/Section01/Definitions.lean\#L52}{textLoss}, \LeanLink{LTIntRelease/Chapter05/Section01/Definitions.lean\#L56}{R}, \LeanLink{LTIntRelease/Chapter05/Section01/Definitions.lean\#L59}{p} \LeanRow{447}{and 3 more}}%
\LeanDef{449}{theorem}{\LeanLink{LTIntRelease/Chapter05/Section01.lean\#L39}{risk\_\allowbreak{}over\_\allowbreak{}prefixes}}%
\LeanDef{450}{definition}{\LeanLink{LTIntRelease/Chapter05/Section01/Definitions.lean\#L75}{Training}}%
\LeanDef{451}{theorem}{\LeanLink{LTIntRelease/Chapter05/Section01.lean\#L58}{gradient\_\allowbreak{}over\_\allowbreak{}repetitions}}%
\LeanDef{452}{theorem}{\LeanLink{LTIntRelease/Chapter05/Section01.lean\#L130}{risk\_\allowbreak{}decrease}}%
\LeanDef{453}{definition}{\LeanLink{LTIntRelease/Chapter05/Section01/Definitions.lean\#L92}{IsTrained}}%
\LeanDef{454}{definition}{\LeanLink{LTIntRelease/Chapter05/Section02/Definitions.lean\#L14}{SemanticHierarchy}, \LeanLink{LTIntRelease/Chapter05/Section02/Definitions.lean\#L27}{Unit}, \LeanLink{LTIntRelease/Chapter05/Section02/Definitions.lean\#L30}{unit} \LeanRow{454}{and 7 more}}%
\LeanDef{455}{theorem}{\LeanLink{LTIntRelease/Chapter05/Section02.lean\#L33}{refinement\_\allowbreak{}of\_\allowbreak{}model\_\allowbreak{}distribution}}%
\LeanDef{456}{theorem}{\LeanLink{LTIntRelease/Chapter05/Section02.lean\#L85}{recognition\_\allowbreak{}hierarchy}}%
\LeanDef{457}{definition}{\LeanLink{LTIntRelease/Support/Literature/ModernS61KL.lean\#L14}{Z}, \LeanLink{LTIntRelease/Chapter05/Section06/Operators.lean\#L334}{q}}%
\LeanDef{460}{definition}{\LeanLink{LTIntRelease/Chapter05/Section03/Definitions.lean\#L71}{relEntropy}}%
\LeanDef{461}{definition}{\LeanLink{LTIntRelease/Chapter05/Section03/Definitions.lean\#L85}{excessLoss}, \LeanLink{LTIntRelease/Chapter05/Section03/Definitions.lean\#L90}{readingLoss}, \LeanLink{LTIntRelease/Chapter05/Section03/Definitions.lean\#L123}{levelExcess} \LeanRow{461}{and 2 more}}%
\LeanDef{462}{theorem}{\LeanLink{LTIntRelease/Chapter05/Section03.lean\#L28}{two\_\allowbreak{}components}}%
\LeanDef{463}{definition}{\LeanLink{LTIntRelease/Chapter05/Section03/Definitions.lean\#L152}{predictiveFactor}, \LeanLink{LTIntRelease/Chapter05/Section03/Definitions.lean\#L161}{separationSq}, \LeanLink{LTIntRelease/Chapter05/Section03/Definitions.lean\#L166}{recoveryError}}%
\LeanDef{464}{theorem, with a note}{\LeanLink{LTIntRelease/Chapter05/Section03.lean\#L80}{sufficient\_\allowbreak{}boundary}}%
\LeanDef{465}{theorem}{\LeanLink{LTIntRelease/Chapter05/Section03.lean\#L152}{transfer\_\allowbreak{}of\_\allowbreak{}loss}}%
\LeanDef{469}{definition}{\LeanLink{LTIntRelease/Chapter05/Section03/Definitions.lean\#L201}{naturalExcessRisk}, \LeanLink{LTIntRelease/Chapter05/Section03/Definitions.lean\#L205}{naturalVariability}, \LeanLink{LTIntRelease/Chapter05/Section03/Definitions.lean\#L209}{naturalSqError}}%
\LeanDef{470}{theorem}{\LeanLink{LTIntRelease/Chapter05/Section03.lean\#L205}{natural\_\allowbreak{}risk\_\allowbreak{}consistency}}%
\LeanDef{471}{definition}{\LeanLink{LTIntRelease/Chapter05/Section03/Definitions.lean\#L229}{score}, \LeanLink{LTIntRelease/Chapter05/Section03/Definitions.lean\#L233}{levelScore}, \LeanLink{LTIntRelease/Chapter05/Section03/Definitions.lean\#L237}{levelProj} \LeanRow{471}{and 5 more}}%
\LeanDef{472}{theorem}{\LeanLink{LTIntRelease/Chapter05/Section03.lean\#L311}{fisher\_\allowbreak{}decomposition}}%
\LeanDef{473}{theorem}{\LeanLink{LTIntRelease/Chapter05/Section03.lean\#L440}{transfer\_\allowbreak{}along\_\allowbreak{}transition}}%
\LeanDef{476}{theorem}{\LeanLink{LTIntRelease/Chapter05/Section04.lean\#L24}{merging\_\allowbreak{}obstruction}}%
\LeanDef{477}{theorem}{\LeanLink{LTIntRelease/Chapter05/Section04.lean\#L129}{recoverable\_\allowbreak{}classes}}%
\LeanDef{478}{definition}{\LeanLink{LTIntRelease/Chapter05/Section04/Definitions.lean\#L30}{PortDomain}, \LeanLink{LTIntRelease/Chapter05/Section04/Definitions.lean\#L66}{pj}, \LeanLink{LTIntRelease/Chapter05/Section04/Definitions.lean\#L69}{qj} \LeanRow{478}{and 3 more}}%
\LeanDef{480}{theorem}{\LeanLink{LTIntRelease/Chapter05/Section04.lean\#L163}{port\_\allowbreak{}sets}}%
\LeanDef{481}{theorem}{\LeanLink{LTIntRelease/Chapter05/Section04.lean\#L238}{computational\_\allowbreak{}contexts}}%
\LeanDef{482}{definition}{\LeanLink{LTIntRelease/Chapter05/Section05/Definitions.lean\#L158}{projU}, \LeanLink{LTIntRelease/Chapter05/Section05/Definitions.lean\#L163}{centerC}, \LeanLink{LTIntRelease/Chapter05/Section05/Definitions.lean\#L183}{Qop} \LeanRow{482}{and 3 more}}%
\LeanDef{484}{definition}{\LeanLink{LTIntRelease/Chapter05/Section05/Definitions.lean\#L198}{JointReader}, \LeanLink{LTIntRelease/Chapter05/Section05/Definitions.lean\#L231}{Gc}, \LeanLink{LTIntRelease/Chapter05/Section05/Definitions.lean\#L241}{Y}, \LeanLink{LTIntRelease/Chapter05/Section05/Definitions.lean\#L244}{Fs}}%
\LeanDef{485}{definition}{\LeanLink{LTIntRelease/Chapter05/Section05/Definitions.lean\#L249}{Zminus}, \LeanLink{LTIntRelease/Chapter05/Section05/Definitions.lean\#L252}{Yminus}, \LeanLink{LTIntRelease/Chapter05/Section05/Definitions.lean\#L258}{Cu} \LeanRow{485}{and 5 more}}%
\LeanDef{486}{definition}{\LeanLink{LTIntRelease/Chapter05/Section05/Definitions.lean\#L279}{zi0}, \LeanLink{LTIntRelease/Chapter05/Section05/Definitions.lean\#L282}{z0}, \LeanLink{LTIntRelease/Chapter05/Section05/Definitions.lean\#L285}{S} \LeanRow{486}{and 3 more}}%
\LeanDef{487}{definition}{\LeanLink{LTIntRelease/Chapter05/Section05/Definitions.lean\#L333}{Tik}, \LeanLink{LTIntRelease/Chapter05/Section05/Definitions.lean\#L337}{BU}, \LeanLink{LTIntRelease/Chapter05/Section05/Definitions.lean\#L341}{B0}}%
\LeanDef{488}{theorem}{\LeanLink{LTIntRelease/Chapter05/Section05.lean\#L49}{forced\_\allowbreak{}use}}%
\LeanDef{489}{theorem}{\LeanLink{LTIntRelease/Chapter05/Section05.lean\#L75}{directional\_\allowbreak{}estimate}}%
\LeanDef{490}{theorem}{\LeanLink{LTIntRelease/Chapter05/Section05.lean\#L112}{content\_\allowbreak{}error}}%
\LeanDef{491}{theorem}{\LeanLink{LTIntRelease/Chapter05/Section05.lean\#L349}{two\_\allowbreak{}operations}}%
\LeanDef{492}{definition}{\LeanLink{LTIntRelease/Chapter05/Section05/Definitions.lean\#L353}{zeroMean}, \LeanLink{LTIntRelease/Chapter05/Section05/Definitions.lean\#L403}{tabOp}, \LeanLink{LTIntRelease/Chapter05/Section05/Definitions.lean\#L410}{hsNorm} \LeanRow{492}{and 2 more}}%
\LeanDef{494}{definition}{\LeanLink{LTIntRelease/Chapter05/Section05/Definitions.lean\#L444}{symEffect}, \LeanLink{LTIntRelease/Chapter05/Section05/Definitions.lean\#L450}{lamMax}, \LeanLink{LTIntRelease/Chapter05/Section05/Definitions.lean\#L454}{lamMin} \LeanRow{494}{and 7 more}}%
\LeanDef{495}{theorem}{\LeanLink{LTIntRelease/Chapter05/Section05.lean\#L382}{sign\_\allowbreak{}after\_\allowbreak{}removal}}%
\LeanDef{497}{definition}{\LeanLink{LTIntRelease/Chapter05/Section05/Definitions.lean\#L533}{NaturalCatalog}, \LeanLink{LTIntRelease/Chapter05/Section05/Definitions.lean\#L564}{q}, \LeanLink{LTIntRelease/Chapter05/Section05/Definitions.lean\#L567}{law} \LeanRow{497}{and 3 more}}%
\LeanDef{498}{theorem}{\LeanLink{LTIntRelease/Chapter05/Section05.lean\#L427}{insensitivity\_\allowbreak{}price}}%
\LeanDef{499}{theorem}{\LeanLink{LTIntRelease/Chapter05/Section05.lean\#L445}{natural\_\allowbreak{}joint\_\allowbreak{}contrast}}%
\LeanDef{501}{theorem}{\LeanLink{LTIntRelease/Chapter05/Section05.lean\#L479}{logit\_\allowbreak{}contrast}}%
\LeanDef{502}{definition}{\LeanLink{LTIntRelease/Chapter05/Section06/Operators.lean\#L163}{remTab}, \LeanLink{LTIntRelease/Chapter05/Section06/Operators.lean\#L185}{opDl}, \LeanLink{LTIntRelease/Chapter05/Section06/Operators.lean\#L189}{opMl}}%
\LeanDef{503}{theorem, with a note}{\LeanLink{LTIntRelease/Chapter05/Section06.lean\#L37}{strong\_\allowbreak{}directions}}%
\LeanDef{507}{definition}{\LeanLink{LTIntRelease/Chapter05/Section06/Operators.lean\#L147}{krNorm}}%
\LeanDef{509}{theorem}{\LeanLink{LTIntRelease/Chapter05/Section06.lean\#L177}{transfer\_\allowbreak{}natural\_\allowbreak{}states}}%
\LeanDef{511}{definition}{\LeanLink{LTIntRelease/Chapter05/Section06/Operators.lean\#L248}{U0}, \LeanLink{LTIntRelease/Chapter05/Section06/Operators.lean\#L304}{m}, \LeanLink{LTIntRelease/Chapter05/Section06/Operators.lean\#L307}{Fstab} \LeanRow{511}{and 8 more}}%
\LeanDef{512}{theorem, with a note}{\LeanLink{LTIntRelease/Chapter05/Section06.lean\#L266}{affine\_\allowbreak{}reading}}%
\LeanDef{513}{theorem}{\LeanLink{LTIntRelease/Chapter05/Section06.lean\#L332}{curvature\_\allowbreak{}free\_\allowbreak{}output}}%
\LeanDef{514}{theorem}{\LeanLink{LTIntRelease/Chapter05/Section06.lean\#L355}{ensemble\_\allowbreak{}volume}}%
\LeanDef{515}{theorem}{\LeanLink{LTIntRelease/Chapter05/Section06.lean\#L400}{natural\_\allowbreak{}cancellation}}%
\LeanDef{516}{theorem}{\LeanLink{LTIntRelease/Chapter05/Section06.lean\#L433}{roles\_\allowbreak{}cancellation}}%
\LeanDef{517}{definition}{\LeanLink{LTIntRelease/Chapter05/Section07/Definitions.lean\#L15}{ReadBlock}, \LeanLink{LTIntRelease/Chapter05/Section07/Definitions.lean\#L19}{readMatrix}, \LeanLink{LTIntRelease/Chapter05/Section07/Definitions.lean\#L51}{MetricModel} \LeanRow{517}{and 2 more}}%
\LeanDef{518}{definition}{\LeanLink{LTIntRelease/Chapter05/Section07/Definitions.lean\#L25}{metricA}, \LeanLink{LTIntRelease/Chapter05/Section07/Definitions.lean\#L30}{metricB}, \LeanLink{LTIntRelease/Chapter05/Section07/Definitions.lean\#L36}{symCoords} \LeanRow{518}{and 4 more}}%
\LeanDef{519}{theorem}{\LeanLink{LTIntRelease/Chapter05/Section07.lean\#L28}{constraint\_\allowbreak{}count}}%
\LeanDef{521}{theorem, with a note}{\LeanLink{LTIntRelease/Chapter05/Section07.lean\#L124}{information\_\allowbreak{}about\_\allowbreak{}metric}}%
\LeanDef{523}{theorem, with a note}{\LeanLink{LTIntRelease/Chapter05/Section07.lean\#L254}{local\_\allowbreak{}acquisition}}%
\LeanDef{524}{theorem}{\LeanLink{LTIntRelease/Chapter05/Section07.lean\#L346}{natural\_\allowbreak{}contrast\_\allowbreak{}coverage}}%
\LeanDef{525}{theorem}{\LeanLink{LTIntRelease/Chapter05/Section07.lean\#L406}{mixed\_\allowbreak{}contrast\_\allowbreak{}identifiability}}%
\LeanDef{526}{theorem}{\LeanLink{LTIntRelease/Chapter05/Section07.lean\#L476}{joint\_\allowbreak{}donor\_\allowbreak{}contrast}}%
\LeanDef{527}{theorem}{\LeanLink{LTIntRelease/Chapter05/Section07.lean\#L562}{joint\_\allowbreak{}compensation}}%
\LeanDef{528}{theorem}{\LeanLink{LTIntRelease/Chapter05/Section07.lean\#L595}{donor\_\allowbreak{}remainders}}%
\LeanDef{529}{definition}{\LeanLink{LTIntRelease/Chapter05/Section08/Lemmas/Tangent.lean\#L30}{AccurateAt}, \LeanLink{LTIntRelease/Chapter05/Section03/Definitions.lean\#L111}{IsObservationHierarchy}}%
\LeanDef{530}{theorem}{\LeanLink{LTIntRelease/Chapter05/Section08.lean\#L21}{tangent\_\allowbreak{}directions}}%
\LeanDef{532}{definition}{\LeanLink{LTIntRelease/Chapter05/Section08/Lemmas/Network.lean\#L19}{TwoPrefixes}, \LeanLink{LTIntRelease/Chapter05/Section08/Lemmas/Network.lean\#L57}{CausalNet}, \LeanLink{LTIntRelease/Chapter05/Section08/Lemmas/Network.lean\#L78}{stateRem} \LeanRow{532}{and 4 more}}%
\LeanDef{533}{theorem}{\LeanLink{LTIntRelease/Chapter05/Section08.lean\#L50}{two\_\allowbreak{}computations}}%
\LeanDef{534}{theorem}{\LeanLink{LTIntRelease/Chapter05/Section08.lean\#L81}{exact\_\allowbreak{}coincidence}}%
\LeanDef{535}{theorem}{\LeanLink{LTIntRelease/Chapter05/Section08.lean\#L107}{external\_\allowbreak{}criterion}}%
\LeanDef{536}{theorem}{\LeanLink{LTIntRelease/Chapter05/Section08.lean\#L128}{coincidence\_\allowbreak{}of\_\allowbreak{}states}}%
\LeanDef{538}{theorem}{\LeanLink{LTIntRelease/Chapter05/Section08.lean\#L155}{local\_\allowbreak{}set\_\allowbreak{}of\_\allowbreak{}optima}}%
\LeanDef{539}{theorem}{\LeanLink{LTIntRelease/Chapter05/Section08.lean\#L200}{two\_\allowbreak{}basins}}%
\LeanDef{540}{definition}{\LeanLink{LTIntRelease/Chapter05/Section08/Lemmas/Cyclic.lean\#L44}{target}, \LeanLink{LTIntRelease/Chapter05/Section08/Lemmas/Cyclic.lean\#L49}{gammaCoef}, \LeanLink{LTIntRelease/Chapter05/Section08/Lemmas/Cyclic.lean\#L31}{classSpace}, \LeanLink{LTIntRelease/Chapter05/Section08/Lemmas/Cyclic.lean\#L80}{softmax\_\allowbreak{}target}}%
\LeanDef{541}{theorem}{\LeanLink{LTIntRelease/Chapter05/Section08.lean\#L263}{removal\_\allowbreak{}cost\_\allowbreak{}and\_\allowbreak{}sign}}%
\LeanDef{542}{definition}{\LeanLink{LTIntRelease/Chapter05/Section09/Definitions.lean\#L52}{text}, \LeanLink{LTIntRelease/Chapter05/Section09/Definitions.lean\#L61}{weight}, \LeanLink{LTIntRelease/Chapter05/Section09/Definitions.lean\#L71}{IsLanguage}}%
\LeanDef{543}{theorem}{\LeanLink{LTIntRelease/Chapter05/Section09.lean\#L18}{two\_\allowbreak{}predictive\_\allowbreak{}contrasts}}%
\LeanDef{544}{definition}{\LeanLink{LTIntRelease/Chapter05/Section09/Definitions.lean\#L120}{halfDiff}, \LeanLink{LTIntRelease/Chapter05/Section09/Definitions.lean\#L123}{coeffOf}, \LeanLink{LTIntRelease/Chapter05/Section09/Definitions.lean\#L126}{removed} \LeanRow{544}{and 3 more}}%
\LeanDef{545}{theorem}{\LeanLink{LTIntRelease/Chapter05/Section09.lean\#L43}{variation\_\allowbreak{}within\_\allowbreak{}classes}}%
\LeanDef{547}{theorem}{\LeanLink{LTIntRelease/Chapter05/Section09.lean\#L98}{summation\_\allowbreak{}over\_\allowbreak{}ports}}%
\LeanDef{548}{theorem}{\LeanLink{LTIntRelease/Chapter05/Section09.lean\#L109}{use\_\allowbreak{}under\_\allowbreak{}bounded\_\allowbreak{}sensitivity}}%
\LeanDef{550}{theorem}{\LeanLink{LTIntRelease/Chapter05/Section09.lean\#L153}{finite\_\allowbreak{}time\_\allowbreak{}attainment}, \LeanLink{LTIntRelease/Chapter05/Section09.lean\#L270}{finite\_\allowbreak{}time\_\allowbreak{}attainment\_\allowbreak{}profile}}%
\LeanDef{552}{theorem, with a note}{\LeanLink{LTIntRelease/Chapter05/Section09.lean\#L333}{equal\_\allowbreak{}scales\_\allowbreak{}of\_\allowbreak{}the\_\allowbreak{}paths}}%
\LeanDef{553}{definition}{\LeanLink{LTIntRelease/Chapter05/Section09/Lemmas/Reading.lean\#L685}{RectTable}, \LeanLink{LTIntRelease/Chapter05/Section09/Lemmas/Profile.lean\#L32}{RectPrefixes}}%
\LeanDef{554}{theorem}{\LeanLink{LTIntRelease/Chapter05/Section09.lean\#L421}{share\_\allowbreak{}of\_\allowbreak{}direct\_\allowbreak{}reading}}%
\LeanDef{555}{theorem, with a note}{\LeanLink{LTIntRelease/Chapter05/Section09.lean\#L461}{finite\_\allowbreak{}acquisition\_\allowbreak{}of\_\allowbreak{}the\_\allowbreak{}code}}%
\LeanDef{556}{theorem}{\LeanLink{LTIntRelease/Chapter05/Section09.lean\#L656}{any\_\allowbreak{}number\_\allowbreak{}of\_\allowbreak{}classes}}%
\LeanDef{559}{definition}{\LeanLink{LTIntRelease/Chapter06/Section01/Definitions.lean\#L36}{Boundary}, \LeanLink{LTIntRelease/Chapter06/Section01/Definitions.lean\#L57}{sensitivity}}%
\LeanDef{560}{definition}{\LeanLink{LTIntRelease/Chapter06/Section01/Definitions.lean\#L61}{undertraining}}%
\LeanDef{561}{theorem}{\LeanLink{LTIntRelease/Chapter06/Section01.lean\#L19}{summation\_\allowbreak{}over\_\allowbreak{}continuations}}%
\LeanDef{562}{theorem}{\LeanLink{LTIntRelease/Chapter06/Section01.lean\#L31}{contribution\_\allowbreak{}of\_\allowbreak{}repetitions}}%
\LeanDef{563}{theorem}{\LeanLink{LTIntRelease/Chapter06/Section01.lean\#L66}{linear\_\allowbreak{}logits}}%
\LeanDef{567}{theorem}{\LeanLink{LTIntRelease/Chapter06/Section01.lean\#L98}{enlargement\_\allowbreak{}of\_\allowbreak{}the\_\allowbreak{}resource}}%
\LeanDef{569}{theorem}{\LeanLink{LTIntRelease/Chapter06/Section01.lean\#L147}{competition\_\allowbreak{}in\_\allowbreak{}natural\_\allowbreak{}training}}%
\LeanDef{570}{definition}{\LeanLink{LTIntRelease/Chapter06/Section02/Definitions.lean\#L36}{Element}}%
\LeanDef{573}{theorem}{\LeanLink{LTIntRelease/Chapter06/Section02.lean\#L20}{gradient\_\allowbreak{}with\_\allowbreak{}respect\_\allowbreak{}to\_\allowbreak{}an\_\allowbreak{}element}}%
\LeanDef{574}{definition}{\LeanLink{LTIntRelease/Chapter06/Section02/Definitions.lean\#L97}{M}, \LeanLink{LTIntRelease/Chapter06/Section02/Definitions.lean\#L101}{Sees}}%
\LeanDef{575}{theorem}{\LeanLink{LTIntRelease/Chapter06/Section02.lean\#L55}{first\_\allowbreak{}variation\_\allowbreak{}of\_\allowbreak{}a\_\allowbreak{}switched\_\allowbreak{}off\_\allowbreak{}element}}%
\LeanDef{576}{theorem}{\LeanLink{LTIntRelease/Chapter06/Section02.lean\#L76}{switching\_\allowbreak{}on\_\allowbreak{}in\_\allowbreak{}one\_\allowbreak{}step}}%
\LeanDef{577}{definition}{\LeanLink{LTIntRelease/Chapter06/Section02/Definitions.lean\#L118}{Trainable}}%
\LeanDef{579}{theorem}{\LeanLink{LTIntRelease/Chapter06/Section02.lean\#L122}{visibility\_\allowbreak{}criterion}}%
\LeanDef{580}{definition}{\LeanLink{LTIntRelease/Chapter06/Section02/Definitions.lean\#L122}{Deficit}}%
\LeanDef{581}{theorem}{\LeanLink{LTIntRelease/Chapter06/Section02.lean\#L199}{switched\_\allowbreak{}off\_\allowbreak{}trainable\_\allowbreak{}element\_\allowbreak{}improves}, \LeanLink{LTIntRelease/Chapter06/Section02.lean\#L211}{redundant\_\allowbreak{}group\_\allowbreak{}is\_\allowbreak{}not\_\allowbreak{}trainable}, \LeanLink{LTIntRelease/Chapter06/Section02.lean\#L244}{visible\_\allowbreak{}undertraining\_\allowbreak{}gap}}%
\LeanDef{582}{theorem}{\LeanLink{LTIntRelease/Chapter06/Section02.lean\#L266}{no\_\allowbreak{}switched\_\allowbreak{}off\_\allowbreak{}trainable\_\allowbreak{}element\_\allowbreak{}at\_\allowbreak{}a\_\allowbreak{}local\_\allowbreak{}minimum}}%
\LeanDef{585}{definition}{\LeanLink{LTIntRelease/Chapter06/Section03/Definitions.lean\#L16}{LabeledSample}}%
\LeanDef{587}{definition}{\LeanLink{LTIntRelease/Chapter06/Section03/Definitions.lean\#L69}{Reads}}%
\LeanDef{588}{definition}{\LeanLink{LTIntRelease/Chapter06/Section03/Definitions.lean\#L75}{contribMatrix}, \LeanLink{LTIntRelease/Chapter06/Section03/Definitions.lean\#L79}{contribSetting}}%
\LeanDef{589}{theorem}{\LeanLink{LTIntRelease/Chapter06/Section03.lean\#L29}{gradient\_\allowbreak{}contributions\_\allowbreak{}and\_\allowbreak{}their\_\allowbreak{}balance}}%
\LeanDef{590}{theorem}{\LeanLink{LTIntRelease/Chapter06/Section03.lean\#L197}{mean\_\allowbreak{}prediction\_\allowbreak{}by\_\allowbreak{}value}}%
\LeanDef{593}{definition}{\LeanLink{LTIntRelease/Chapter06/Section03/Definitions.lean\#L103}{FreeCoordinate}}%
\LeanDef{594}{theorem, with a note}{\LeanLink{LTIntRelease/Chapter06/Section03.lean\#L239}{width\_\allowbreak{}of\_\allowbreak{}a\_\allowbreak{}two\_\allowbreak{}factor\_\allowbreak{}interface}}%
\LeanDef{595}{theorem}{\LeanLink{LTIntRelease/Chapter06/Section03.lean\#L287}{acquisition\_\allowbreak{}saving\_\allowbreak{}for\_\allowbreak{}a\_\allowbreak{}ready\_\allowbreak{}made\_\allowbreak{}representation}}%
\LeanDef{597}{theorem}{\LeanLink{LTIntRelease/Chapter06/Section03.lean\#L341}{quantitative\_\allowbreak{}gradient\_\allowbreak{}contributions}}%
\LeanDef{598}{theorem}{\LeanLink{LTIntRelease/Chapter06/Section03.lean\#L401}{accessible\_\allowbreak{}acquisition\_\allowbreak{}of\_\allowbreak{}a\_\allowbreak{}natural\_\allowbreak{}labeled\_\allowbreak{}sample}}%
\LeanDef{599}{theorem}{\LeanLink{LTIntRelease/Chapter06/Section03.lean\#L456}{acquisition\_\allowbreak{}under\_\allowbreak{}a\_\allowbreak{}lower\_\allowbreak{}bound\_\allowbreak{}on\_\allowbreak{}the\_\allowbreak{}adjoint\_\allowbreak{}jacobian}}%
\LeanDef{600}{theorem}{\LeanLink{LTIntRelease/Chapter06/Section03.lean\#L511}{elimination\_\allowbreak{}of\_\allowbreak{}accessible\_\allowbreak{}functional\_\allowbreak{}variability}}%
\LeanDef{601}{theorem}{\LeanLink{LTIntRelease/Chapter06/Section03.lean\#L574}{forced\_\allowbreak{}remainder\_\allowbreak{}under\_\allowbreak{}preservation\_\allowbreak{}of\_\allowbreak{}readings}}%
\LeanDef{602}{definition}{\LeanLink{LTIntRelease/Chapter06/Section04/Definitions.lean\#L75}{Contrasts}, \LeanLink{LTIntRelease/Chapter06/Section04/Definitions.lean\#L87}{Difference}, \LeanLink{LTIntRelease/Chapter06/Section04/Definitions.lean\#L96}{mass} \LeanRow{602}{and 9 more}}%
\LeanDef{604}{definition}{\LeanLink{LTIntRelease/Chapter06/Section04/Definitions.lean\#L142}{EventGraph}, \LeanLink{LTIntRelease/Chapter06/Section04/Definitions.lean\#L153}{eval}, \LeanLink{LTIntRelease/Chapter06/Section04/Definitions.lean\#L159}{Path} \LeanRow{604}{and 2 more}}%
\LeanDef{605}{theorem}{\LeanLink{LTIntRelease/Chapter06/Section04.lean\#L23}{first\_\allowbreak{}formation}}%
\LeanDef{607}{definition}{\LeanLink{LTIntRelease/Chapter06/Section04/Definitions.lean\#L196}{EarlyBoundary}}%
\LeanDef{608}{definition}{\LeanLink{LTIntRelease/Chapter06/Section04/Definitions.lean\#L179}{record}, \LeanLink{LTIntRelease/Chapter06/Section04/Definitions.lean\#L184}{residual}, \LeanLink{LTIntRelease/Chapter06/Section04/Definitions.lean\#L187}{substituted} \LeanRow{608}{and 4 more}}%
\LeanDef{610}{definition}{\LeanLink{LTIntRelease/Chapter06/Section04/Definitions.lean\#L229}{accessibility}}%
\LeanDef{612}{theorem}{\LeanLink{LTIntRelease/Chapter06/Section04.lean\#L91}{new\_\allowbreak{}direction}}%
\LeanDef{613}{theorem}{\LeanLink{LTIntRelease/Chapter06/Section04.lean\#L168}{row\_\allowbreak{}space\_\allowbreak{}rotation}}%
\LeanDef{615}{theorem}{\LeanLink{LTIntRelease/Chapter06/Section04.lean\#L217}{upstream\_\allowbreak{}signal}}%
\LeanDef{616}{definition}{\LeanLink{LTIntRelease/Chapter06/Section05/Definitions.lean\#L17}{response}, \LeanLink{LTIntRelease/Chapter06/Section05/Definitions.lean\#L21}{natural}, \LeanLink{LTIntRelease/Chapter06/Section05/Definitions.lean\#L27}{recipientMean} \LeanRow{616}{and 2 more}}%
\LeanDef{617}{definition}{\LeanLink{LTIntRelease/Chapter06/Section05/Definitions.lean\#L44}{rho}, \LeanLink{LTIntRelease/Chapter06/Section05/Definitions.lean\#L47}{rhoBar}, \LeanLink{LTIntRelease/Chapter06/Section05/Definitions.lean\#L50}{rhoHat} \LeanRow{617}{and 4 more}}%
\LeanDef{618}{definition}{\LeanLink{LTIntRelease/Chapter06/Section05/Definitions.lean\#L67}{direction}, \LeanLink{LTIntRelease/Chapter06/Section05/Definitions.lean\#L70}{participation}, \LeanLink{LTIntRelease/Chapter06/Section05/Definitions.lean\#L73}{valueParticipation}}%
\LeanDef{619}{theorem}{\LeanLink{LTIntRelease/Chapter06/Section05.lean\#L19}{sign\_\allowbreak{}of\_\allowbreak{}participation}}%
\LeanDef{620}{theorem}{\LeanLink{LTIntRelease/Chapter06/Section05.lean\#L46}{bypass}}%
\LeanDef{621}{theorem}{\LeanLink{LTIntRelease/Chapter06/Section05.lean\#L92}{decomposition\_\allowbreak{}and\_\allowbreak{}test}}%
\LeanDef{622}{definition}{\LeanLink{LTIntRelease/Chapter06/Section06/Definitions.lean\#L24}{portResponse}, \LeanLink{LTIntRelease/Chapter06/Section06/Definitions.lean\#L27}{groupResponse}, \LeanLink{LTIntRelease/Chapter06/Section06/Definitions.lean\#L33}{Reads}, \LeanLink{LTIntRelease/Chapter06/Section06/Definitions.lean\#L50}{FirstConnection}}%
\LeanDef{623}{theorem}{\LeanLink{LTIntRelease/Chapter06/Section06.lean\#L20}{reading\_\allowbreak{}in\_\allowbreak{}natural\_\allowbreak{}act}}%
\LeanDef{624}{theorem, with a note}{\LeanLink{LTIntRelease/Chapter06/Section06.lean\#L37}{test\_\allowbreak{}by\_\allowbreak{}two\_\allowbreak{}boundaries}}%
\LeanDef{625}{theorem}{\LeanLink{LTIntRelease/Chapter06/Section06.lean\#L115}{use\_\allowbreak{}on\_\allowbreak{}live\_\allowbreak{}boundary}}%
\LeanDef{626}{theorem}{\LeanLink{LTIntRelease/Chapter06/Section06.lean\#L208}{first\_\allowbreak{}connection}}%
\LeanDef{627}{theorem}{\LeanLink{LTIntRelease/Chapter06/Section06.lean\#L219}{formation\_\allowbreak{}from\_\allowbreak{}value}}%
\LeanDef{629}{definition}{\LeanLink{LTIntRelease/Chapter06/Section06/Definitions.lean\#L65}{AffineInterface}, \LeanLink{LTIntRelease/Chapter06/Section06/Definitions.lean\#L80}{logits}, \LeanLink{LTIntRelease/Chapter06/Section06/Definitions.lean\#L83}{excessRisk} \LeanRow{629}{and 7 more}}%
\LeanDef{630}{theorem, with a note}{\LeanLink{LTIntRelease/Chapter06/Section06.lean\#L268}{saturation\_\allowbreak{}of\_\allowbreak{}the\_\allowbreak{}width}}%
\LeanDef{631}{theorem}{\LeanLink{LTIntRelease/Chapter06/Section06.lean\#L343}{tangent\_\allowbreak{}acquisition}}%
\LeanDef{632}{theorem}{\LeanLink{LTIntRelease/Chapter06/Section06.lean\#L416}{saturation\_\allowbreak{}under\_\allowbreak{}accessible\_\allowbreak{}signal}}%
\LeanDef{633}{theorem, with a note}{\LeanLink{LTIntRelease/Chapter06/Section06.lean\#L477}{invariance\_\allowbreak{}under\_\allowbreak{}nonzero\_\allowbreak{}deficit}}%
\LeanDef{634}{theorem}{\LeanLink{LTIntRelease/Chapter06/Section06.lean\#L557}{unbalanced\_\allowbreak{}weights}}%
\LeanDef{635}{theorem}{\LeanLink{LTIntRelease/Chapter06/Section06.lean\#L639}{nonlinear\_\allowbreak{}reader}}%
\LeanDef{636}{definition}{\LeanLink{LTIntRelease/Chapter06/Section07/Definitions.lean\#L76}{residualOutside}, \LeanLink{LTIntRelease/Chapter06/Section07/Definitions.lean\#L81}{classWeight}, \LeanLink{LTIntRelease/Chapter06/Section07/Definitions.lean\#L84}{classLaw} \LeanRow{636}{and 4 more}}%
\LeanDef{637}{definition}{\LeanLink{LTIntRelease/Chapter06/Section07/Definitions.lean\#L53}{LipOn}, \LeanLink{LTIntRelease/Chapter06/Section07/Definitions.lean\#L65}{affineBudgets}, \LeanLink{LTIntRelease/Chapter06/Section07/Definitions.lean\#L71}{nonaffinity}}%
\LeanDef{639}{theorem}{\LeanLink{LTIntRelease/Chapter06/Section07.lean\#L26}{recognition\_\allowbreak{}after\_\allowbreak{}deletion}}%
\LeanDef{640}{theorem}{\LeanLink{LTIntRelease/Chapter06/Section07.lean\#L48}{nonaffinity\_\allowbreak{}le\_\allowbreak{}curvature}}%
\LeanDef{641}{theorem}{\LeanLink{LTIntRelease/Chapter06/Section07.lean\#L62}{uniform\_\allowbreak{}estimate}}%
\LeanDef{642}{theorem}{\LeanLink{LTIntRelease/Chapter06/Section07.lean\#L108}{preserved\_\allowbreak{}moments}}%
\LeanDef{643}{theorem}{\LeanLink{LTIntRelease/Chapter06/Section07.lean\#L154}{no\_\allowbreak{}continuation\_\allowbreak{}distinguishes}}%
\LeanDef{644}{theorem}{\LeanLink{LTIntRelease/Chapter06/Section07.lean\#L191}{estimate\_\allowbreak{}by\_\allowbreak{}directions}}%
\LeanDef{645}{theorem}{\LeanLink{LTIntRelease/Chapter06/Section07.lean\#L218}{shifted\_\allowbreak{}reference\_\allowbreak{}point}}%
\LeanDef{646}{definition}{\LeanLink{LTIntRelease/Chapter06/Section07/Definitions.lean\#L104}{mixedState}, \LeanLink{LTIntRelease/Chapter06/Section07/Definitions.lean\#L107}{recordRegion}, \LeanLink{LTIntRelease/Chapter06/Section07/Definitions.lean\#L111}{pairNorm}, \LeanLink{LTIntRelease/Chapter06/Section07/Definitions.lean\#L115}{individualError}}%
\LeanDef{647}{theorem}{\LeanLink{LTIntRelease/Chapter06/Section07.lean\#L226}{common\_\allowbreak{}affine\_\allowbreak{}approximation}}%
\LeanDef{648}{theorem}{\LeanLink{LTIntRelease/Chapter06/Section07.lean\#L255}{tangent\_\allowbreak{}approximation}}%
\LeanDef{649}{theorem}{\LeanLink{LTIntRelease/Chapter06/Section07.lean\#L289}{individual\_\allowbreak{}substitution}}%
\LeanDef{650}{definition}{\LeanLink{LTIntRelease/Chapter06/Section08/Definitions.lean\#L230}{PortPrice}}%
\LeanDef{652}{theorem}{\LeanLink{LTIntRelease/Chapter06/Section08.lean\#L28}{price\_\allowbreak{}of\_\allowbreak{}residual\_\allowbreak{}path}}%
\LeanDef{653}{theorem}{\LeanLink{LTIntRelease/Chapter06/Section08.lean\#L62}{two\_\allowbreak{}independent\_\allowbreak{}roles}}%
\LeanDef{654}{theorem}{\LeanLink{LTIntRelease/Chapter06/Section08.lean\#L108}{payment\_\allowbreak{}for\_\allowbreak{}two\_\allowbreak{}ways\_\allowbreak{}of\_\allowbreak{}reading}}%
\LeanDef{655}{theorem}{\LeanLink{LTIntRelease/Chapter06/Section08.lean\#L199}{natural\_\allowbreak{}donor\_\allowbreak{}comparison}}%
\LeanDef{656}{definition}{\LeanLink{LTIntRelease/Chapter06/Section08/Definitions.lean\#L338}{AttainsMinimum}}%
\LeanDef{657}{theorem}{\LeanLink{LTIntRelease/Chapter06/Section08.lean\#L247}{comparison\_\allowbreak{}of\_\allowbreak{}complete\_\allowbreak{}computations}}%
\LeanDef{658}{theorem}{\LeanLink{LTIntRelease/Chapter06/Section08.lean\#L273}{linear\_\allowbreak{}accessibility}}%
\LeanDef{660}{theorem}{\LeanLink{LTIntRelease/Chapter06/Section08.lean\#L308}{free\_\allowbreak{}coordinates}}%
\LeanDef{661}{theorem}{\LeanLink{LTIntRelease/Chapter06/Section08.lean\#L353}{sufficient\_\allowbreak{}reserve}}%
\LeanDef{662}{theorem}{\LeanLink{LTIntRelease/Chapter06/Section08.lean\#L423}{exact\_\allowbreak{}substitution\_\allowbreak{}at\_\allowbreak{}minimum}}%
\LeanDef{663}{definition}{\LeanLink{LTIntRelease/Chapter06/Section08/Definitions.lean\#L64}{JointPrice}}%
\LeanDef{664}{theorem}{\LeanLink{LTIntRelease/Chapter06/Section08.lean\#L469}{joint\_\allowbreak{}economic\_\allowbreak{}gap}}%
\LeanDef{665}{theorem}{\LeanLink{LTIntRelease/Chapter06/Section08.lean\#L506}{budget\_\allowbreak{}without\_\allowbreak{}neutral\_\allowbreak{}deletion}}%
\LeanDef{666}{theorem}{\LeanLink{LTIntRelease/Chapter06/Section08.lean\#L594}{spectral\_\allowbreak{}budget}}%
\LeanDef{667}{theorem}{\LeanLink{LTIntRelease/Chapter06/Section08.lean\#L635}{assembly\_\allowbreak{}from\_\allowbreak{}donors}}%
\LeanDef{668}{theorem}{\LeanLink{LTIntRelease/Chapter06/Section09.lean\#L25}{two\_\allowbreak{}signs\_\allowbreak{}for\_\allowbreak{}one\_\allowbreak{}law}}%
\LeanDef{669}{theorem}{\LeanLink{LTIntRelease/Chapter06/Section09.lean\#L226}{detection\_\allowbreak{}of\_\allowbreak{}dependence}}%
\LeanDef{671}{theorem}{\LeanLink{LTIntRelease/Chapter06/Section09.lean\#L287}{exact\_\allowbreak{}update\_\allowbreak{}of\_\allowbreak{}an\_\allowbreak{}affine\_\allowbreak{}reader}}%
\LeanDef{672}{theorem}{\LeanLink{LTIntRelease/Chapter06/Section09.lean\#L340}{accumulated\_\allowbreak{}term\_\allowbreak{}on\_\allowbreak{}a\_\allowbreak{}late\_\allowbreak{}interval}}%
\LeanDef{679}{theorem}{\LeanLink{LTIntRelease/Chapter07/Section01.lean\#L18}{information\_\allowbreak{}criterion}}%
\LeanDef{680}{theorem}{\LeanLink{LTIntRelease/Chapter07/Section01.lean\#L53}{refinement\_\allowbreak{}by\_\allowbreak{}the\_\allowbreak{}continuation\_\allowbreak{}law}}%
\LeanDef{681}{theorem}{\LeanLink{LTIntRelease/Chapter07/Section01.lean\#L79}{joint\_\allowbreak{}masses\_\allowbreak{}and\_\allowbreak{}contrasts}}%
\LeanDef{682}{theorem}{\LeanLink{LTIntRelease/Chapter07/Section01.lean\#L89}{change\_\allowbreak{}of\_\allowbreak{}the\_\allowbreak{}upper\_\allowbreak{}observation}}%
\LeanDef{684}{theorem, with a note}{\LeanLink{LTIntRelease/Chapter07/Section01.lean\#L102}{stable\_\allowbreak{}reconstruction}}%
\LeanDef{685}{theorem}{\LeanLink{LTIntRelease/Chapter07/Section02.lean\#L24}{replay\_\allowbreak{}on\_\allowbreak{}the\_\allowbreak{}complete\_\allowbreak{}marked\_\allowbreak{}boundary}}%
\LeanDef{690}{theorem}{\LeanLink{LTIntRelease/Chapter07/Section02.lean\#L57}{transfer\_\allowbreak{}of\_\allowbreak{}a\_\allowbreak{}donor\_\allowbreak{}record}}%
\LeanDef{692}{theorem}{\LeanLink{LTIntRelease/Chapter07/Section02.lean\#L154}{correspondence\_\allowbreak{}of\_\allowbreak{}classes\_\allowbreak{}and\_\allowbreak{}responses}}%
\LeanDef{694}{theorem}{\LeanLink{LTIntRelease/Chapter07/Section02.lean\#L254}{invariant\_\allowbreak{}part\_\allowbreak{}of\_\allowbreak{}a\_\allowbreak{}finite\_\allowbreak{}table}}%
\LeanDef{695}{theorem, with a note}{\LeanLink{LTIntRelease/Chapter07/Section02.lean\#L309}{sufficiency\_\allowbreak{}and\_\allowbreak{}informational\_\allowbreak{}roles}}%
\LeanDef{697}{theorem}{\LeanLink{LTIntRelease/Chapter07/Section02.lean\#L372}{uniqueness\_\allowbreak{}of\_\allowbreak{}a\_\allowbreak{}traced\_\allowbreak{}record}}%
\LeanDef{700}{theorem}{\LeanLink{LTIntRelease/Chapter07/Section02.lean\#L384}{directed\_\allowbreak{}joint\_\allowbreak{}causal\_\allowbreak{}contrast}}%
\LeanDef{701}{theorem}{\LeanLink{LTIntRelease/Chapter07/Section02.lean\#L459}{comparison\_\allowbreak{}of\_\allowbreak{}mixed\_\allowbreak{}and\_\allowbreak{}natural\_\allowbreak{}law}}%
\LeanDef{702}{definition}{\LeanLink{LTIntRelease/Chapter07/Core/Localization.lean\#L14}{mix}, \LeanLink{LTIntRelease/Chapter07/Core/Localization.lean\#L101}{Proper}, \LeanLink{LTIntRelease/Chapter07/Core/Localization.lean\#L82}{Row} \LeanRow{702}{and 3 more}}%
\LeanDef{704}{definition}{\LeanLink{LTIntRelease/Chapter07/Core/Localization.lean\#L14}{mix}, \LeanLink{LTIntRelease/Chapter07/Core/Localization.lean\#L101}{Proper}, \LeanLink{LTIntRelease/Chapter07/Core/Localization.lean\#L82}{Row} \LeanRow{704}{and 3 more}}%
\LeanDef{706}{theorem}{\LeanLink{LTIntRelease/Chapter07/Section03.lean\#L21}{exact\_\allowbreak{}selection}}%
\LeanDef{708}{theorem}{\LeanLink{LTIntRelease/Chapter07/Section03.lean\#L60}{consistent\_\allowbreak{}overlapping\_\allowbreak{}mixing}}%
\LeanDef{709}{theorem}{\LeanLink{LTIntRelease/Chapter07/Section03.lean\#L103}{probabilistic\_\allowbreak{}natural\_\allowbreak{}closure}}%
\LeanDef{711}{theorem}{\LeanLink{LTIntRelease/Chapter07/Section03.lean\#L197}{finite\_\allowbreak{}certificate}}%
\LeanDef{712}{definition}{\LeanLink{LTIntRelease/Chapter07/Section04/Definitions.lean\#L19}{WorkingSetup}}%
\LeanDef{713}{definition}{\LeanLink{LTIntRelease/Chapter07/Section04/Definitions.lean\#L27}{layers}}%
\LeanDef{714}{theorem}{\LeanLink{LTIntRelease/Chapter07/Section04.lean\#L18}{finest\_\allowbreak{}common\_\allowbreak{}partition}}%
\LeanDef{716}{definition}{\LeanLink{LTIntRelease/Chapter07/Section04/Definitions.lean\#L30}{localCost}, \LeanLink{LTIntRelease/Chapter07/Section04/Definitions.lean\#L34}{leastWork}}%
\LeanDef{717}{theorem}{\LeanLink{LTIntRelease/Chapter07/Section04.lean\#L68}{restoration\_\allowbreak{}of\_\allowbreak{}closed\_\allowbreak{}parts}}%
\LeanDef{718}{theorem}{\LeanLink{LTIntRelease/Chapter07/Section04.lean\#L76}{existence\_\allowbreak{}of\_\allowbreak{}proper\_\allowbreak{}group}}%
\LeanDef{719}{theorem}{\LeanLink{LTIntRelease/Chapter07/Section04.lean\#L100}{bounds\_\allowbreak{}on\_\allowbreak{}minimal\_\allowbreak{}size}}%
\LeanDef{720}{theorem}{\LeanLink{LTIntRelease/Chapter07/Section04.lean\#L136}{restricted\_\allowbreak{}catalog}, \LeanLink{LTIntRelease/Chapter07/Section04.lean\#L158}{rectangular\_\allowbreak{}case}}%
\LeanDef{722}{theorem}{\LeanLink{LTIntRelease/Chapter07/Section04.lean\#L193}{exact\_\allowbreak{}solution\_\allowbreak{}through\_\allowbreak{}forbidden\_\allowbreak{}sets}}%
\LeanDef{723}{theorem}{\LeanLink{LTIntRelease/Chapter07/Section04.lean\#L286}{witness\_\allowbreak{}at\_\allowbreak{}intermediate\_\allowbreak{}boundary}}%
\LeanDef{724}{theorem}{\LeanLink{LTIntRelease/Chapter07/Section04.lean\#L316}{limit\_\allowbreak{}of\_\allowbreak{}inference}}%
\LeanDef{725}{theorem}{\LeanLink{LTIntRelease/Chapter07/Section05.lean\#L16}{sharpness\_\allowbreak{}of\_\allowbreak{}local\_\allowbreak{}cost\_\allowbreak{}bounds}}%
\LeanDef{727}{theorem}{\LeanLink{LTIntRelease/Chapter07/Section05.lean\#L80}{realization\_\allowbreak{}by\_\allowbreak{}a\_\allowbreak{}causal\_\allowbreak{}block}}%
\LeanDef{729}{definition}{\LeanLink{LTIntRelease/Chapter07/Section06/Definitions.lean\#L12}{Census}}%
\LeanDef{731}{definition}{\LeanLink{LTIntRelease/Chapter07/Section06/Definitions.lean\#L32}{TrialFamily}}%
\LeanDef{732}{theorem}{\LeanLink{LTIntRelease/Chapter07/Section06.lean\#L22}{accounting\_\allowbreak{}and\_\allowbreak{}completeness}}%
\LeanDef{733}{theorem}{\LeanLink{LTIntRelease/Chapter07/Section06.lean\#L67}{monotonicity\_\allowbreak{}under\_\allowbreak{}refinement}}%
\LeanDef{736}{theorem}{\LeanLink{LTIntRelease/Chapter07/Section06.lean\#L93}{incomplete\_\allowbreak{}information}}%
\LeanDef{737}{theorem}{\LeanLink{LTIntRelease/Chapter07/Section06.lean\#L112}{stability\_\allowbreak{}of\_\allowbreak{}recognition}, \LeanLink{LTIntRelease/Chapter07/Section06.lean\#L129}{transfer\_\allowbreak{}of\_\allowbreak{}the\_\allowbreak{}experiment}}%
\LeanDef{738}{theorem}{\LeanLink{LTIntRelease/Chapter07/Section06.lean\#L165}{bound\_\allowbreak{}on\_\allowbreak{}attainable\_\allowbreak{}states}}%
\LeanDef{739}{definition}{\LeanLink{LTIntRelease/Chapter08/Section01/Definitions.lean\#L15}{LanguageAlgebra}}%
\LeanDef{741}{theorem}{\LeanLink{LTIntRelease/Chapter08/Section01.lean\#L19}{first\_\allowbreak{}map}}%
\LeanDef{742}{definition}{\LeanLink{LTIntRelease/Chapter08/Section01/Definitions.lean\#L67}{strictApply}, \LeanLink{LTIntRelease/Chapter08/Section01/Definitions.lean\#L74}{JointHistory}, \LeanLink{LTIntRelease/Chapter08/Section01/Definitions.lean\#L97}{State} \LeanRow{742}{and 3 more}}%
\LeanDef{743}{theorem}{\LeanLink{LTIntRelease/Chapter08/Section01.lean\#L71}{joint\_\allowbreak{}composition}}%
\LeanDef{746}{definition}{\LeanLink{LTIntRelease/Chapter08/Section02/Definitions.lean\#L39}{excessRisk}}%
\LeanDef{747}{theorem}{\LeanLink{LTIntRelease/Chapter08/Section02.lean\#L19}{observable\_\allowbreak{}correspondence}}%
\LeanDef{748}{theorem}{\LeanLink{LTIntRelease/Chapter08/Section02.lean\#L98}{distinguishability\_\allowbreak{}at\_\allowbreak{}nonzero\_\allowbreak{}risk}}%
\LeanDef{749}{definition}{\LeanLink{LTIntRelease/Chapter08/Section03/Definitions.lean\#L18}{SiteRepresentation}, \LeanLink{LTIntRelease/Chapter08/Section03/Definitions.lean\#L35}{SiteSystem}, \LeanLink{LTIntRelease/Chapter08/Section03/Definitions.lean\#L43}{Covered} \LeanRow{749}{and 6 more}}%
\LeanDef{750}{theorem}{\LeanLink{LTIntRelease/Chapter08/Section03.lean\#L19}{second\_\allowbreak{}map\_\allowbreak{}correct}}%
\LeanDef{752}{theorem}{\LeanLink{LTIntRelease/Chapter08/Section03.lean\#L41}{internal\_\allowbreak{}homomorphism}}%
\LeanDef{753}{theorem}{\LeanLink{LTIntRelease/Chapter08/Section03.lean\#L85}{composition\_\allowbreak{}of\_\allowbreak{}two\_\allowbreak{}maps}}%
\LeanDef{754}{theorem}{\LeanLink{LTIntRelease/Chapter08/Section03.lean\#L106}{controlled\_\allowbreak{}response}}%
\LeanDef{756}{theorem}{\LeanLink{LTIntRelease/Chapter08/Section03.lean\#L119}{economic\_\allowbreak{}output\_\allowbreak{}trial}}%
\LeanDef{757}{theorem}{\LeanLink{LTIntRelease/Chapter08/Section03.lean\#L151}{exact\_\allowbreak{}correspondence\_\allowbreak{}of\_\allowbreak{}actions}}%
\LeanDef{758}{theorem}{\LeanLink{LTIntRelease/Chapter08/Section04.lean\#L18}{full\_\allowbreak{}signature\_\allowbreak{}witness}}%
\LeanDef{759}{theorem}{\LeanLink{LTIntRelease/Chapter08/Section04.lean\#L60}{mass\_\allowbreak{}error\_\allowbreak{}accumulation}}%
\LeanDef{760}{theorem}{\LeanLink{LTIntRelease/Chapter08/Section05.lean\#L15}{autoregressive\_\allowbreak{}correspondence}}%
\LeanDef{761}{theorem}{\LeanLink{LTIntRelease/Chapter08/Section05.lean\#L161}{availability\_\allowbreak{}of\_\allowbreak{}continuations}}%
\LeanDef{762}{theorem}{\LeanLink{LTIntRelease/Chapter08/Section05.lean\#L198}{calibrated\_\allowbreak{}transitions}}%
\LeanDef{763}{definition}{\LeanLink{LTIntRelease/Chapter08/Section06/Definitions.lean\#L15}{TrialCatalog}}%
\LeanDef{764}{definition}{\LeanLink{LTIntRelease/Chapter08/Section06/Definitions.lean\#L65}{discrepancy}}%
\LeanDef{765}{definition}{\LeanLink{LTIntRelease/Chapter08/Section06/Definitions.lean\#L120}{defect}}%
\LeanDef{767}{theorem}{\LeanLink{LTIntRelease/Chapter08/Section06.lean\#L30}{estimates\_\allowbreak{}by\_\allowbreak{}histories}}%
\LeanDef{768}{definition}{\LeanLink{LTIntRelease/Chapter08/Section06/Definitions.lean\#L167}{defect}}%
\LeanDef{770}{theorem}{\LeanLink{LTIntRelease/Chapter08/Section06.lean\#L71}{signature\_\allowbreak{}error\_\allowbreak{}by\_\allowbreak{}risk}}%
\LeanDef{771}{definition}{\LeanLink{LTIntRelease/Chapter08/Section07/Definitions.lean\#L63}{saving}}%
\LeanDef{772}{theorem}{\LeanLink{LTIntRelease/Chapter08/Section07.lean\#L23}{contrast\_\allowbreak{}of\_\allowbreak{}contributions}}%
\LeanDef{773}{definition}{\LeanLink{LTIntRelease/Chapter08/Section08/Definitions.lean\#L92}{naturalPart}, \LeanLink{LTIntRelease/Chapter08/Section08/Definitions.lean\#L95}{residualPart}}%
\LeanDef{774}{theorem}{\LeanLink{LTIntRelease/Chapter08/Section08.lean\#L27}{natural\_\allowbreak{}part\_\allowbreak{}of\_\allowbreak{}defect}}%
\LeanDef{775}{theorem}{\LeanLink{LTIntRelease/Chapter08/Section08.lean\#L42}{defect\_\allowbreak{}along\_\allowbreak{}trajectory}}%
\LeanDef{776}{theorem}{\LeanLink{LTIntRelease/Chapter08/Section08.lean\#L121}{sensitivity\_\allowbreak{}under\_\allowbreak{}several\_\allowbreak{}uses}}%
\LeanDef{777}{theorem}{\LeanLink{LTIntRelease/Chapter08/Section09.lean\#L16}{training\_\allowbreak{}under\_\allowbreak{}acquisition\_\allowbreak{}cost}}%
\LeanDef{778}{theorem}{\LeanLink{LTIntRelease/Chapter08/Section09.lean\#L97}{progress\_\allowbreak{}iff\_\allowbreak{}gradient}}%
\LeanDef{780}{theorem}{\LeanLink{LTIntRelease/Chapter08/Section10.lean\#L19}{probabilistic\_\allowbreak{}decrease}}%
\LeanDef{782}{theorem}{\LeanLink{LTIntRelease/Chapter08/Section10.lean\#L146}{direct\_\allowbreak{}mosaic\_\allowbreak{}contract}}%
\LeanDef{783}{theorem}{\LeanLink{LTIntRelease/Chapter08/Section10.lean\#L183}{functional\_\allowbreak{}error\_\allowbreak{}bound}}%
\LeanDef{784}{theorem}{\LeanLink{LTIntRelease/Chapter08/Section10.lean\#L213}{summary\_\allowbreak{}bound\_\allowbreak{}by\_\allowbreak{}groups}}%
\LeanDef{785}{theorem}{\LeanLink{LTIntRelease/Chapter08/Section10.lean\#L332}{chain\_\allowbreak{}total\_\allowbreak{}variation}}%
\LeanDef{787}{theorem}{\LeanLink{LTIntRelease/Chapter08/Section10.lean\#L347}{exact\_\allowbreak{}discrete\_\allowbreak{}factor}}%
\LeanDef{788}{theorem}{\LeanLink{LTIntRelease/Chapter08/Section11.lean\#L26}{differential\_\allowbreak{}condition}}%
\LeanDef{789}{theorem}{\LeanLink{LTIntRelease/Chapter08/Section11.lean\#L98}{limiting\_\allowbreak{}defect}}%
\LeanDef{790}{theorem}{\LeanLink{LTIntRelease/Chapter08/Section11.lean\#L119}{directed\_\allowbreak{}contract}}%
\LeanDef{792}{theorem}{\LeanLink{LTIntRelease/Chapter08/Section11.lean\#L178}{rank\_\allowbreak{}restriction}}%
\LeanDef{793}{theorem, with a note}{\LeanLink{LTIntRelease/Chapter08/Section12.lean\#L25}{saving\_\allowbreak{}does\_\allowbreak{}not\_\allowbreak{}determine\_\allowbreak{}trajectory}}%
\LeanDef{794}{definition}{\LeanLink{LTIntRelease/Chapter08/Section13/Definitions.lean\#L165}{IsAccommodationHomomorphism}}%
\LeanDef{798}{theorem}{\LeanLink{LTIntRelease/Chapter08/Section13.lean\#L23}{functional\_\allowbreak{}defect\_\allowbreak{}along\_\allowbreak{}training}}%
\LeanDef{799}{definition}{\LeanLink{LTIntRelease/Chapter08/Section14/Definitions.lean\#L28}{RouteChange}}%
\LeanDef{800}{definition}{\LeanLink{LTIntRelease/Chapter08/Section14/Definitions.lean\#L110}{AccommodationConditions}}%
\LeanDef{801}{theorem}{\LeanLink{LTIntRelease/Chapter08/Section14.lean\#L34}{accommodative\_\allowbreak{}homomorphism}}%
\LeanDef{802}{theorem}{\LeanLink{LTIntRelease/Chapter08/Section14.lean\#L165}{stably\_\allowbreak{}positive\_\allowbreak{}saving}}%
\LeanDef{803}{theorem}{\LeanLink{LTIntRelease/Chapter08/Section14.lean\#L236}{sufficient\_\allowbreak{}criteria}}%
\LeanDef{804}{theorem}{\LeanLink{LTIntRelease/Chapter08/Section14.lean\#L304}{target\_\allowbreak{}on\_\allowbreak{}stop\_\allowbreak{}symbol}}%
\LeanDef{805}{theorem}{\LeanLink{LTIntRelease/AppendixA/Section01.lean\#L14}{uniform\_\allowbreak{}composition}}%
\LeanDef{806}{theorem}{\LeanLink{LTIntRelease/AppendixA/Section01.lean\#L62}{finite\_\allowbreak{}position\_\allowbreak{}token\_\allowbreak{}selectors}}%
\LeanDef{807}{theorem}{\LeanLink{LTIntRelease/AppendixA/Section01.lean\#L106}{separation\_\allowbreak{}of\_\allowbreak{}a\_\allowbreak{}finite\_\allowbreak{}domain}}%
\LeanDef{808}{theorem}{\LeanLink{LTIntRelease/AppendixA/Section01.lean\#L144}{scalar\_\allowbreak{}separation\_\allowbreak{}of\_\allowbreak{}a\_\allowbreak{}finite\_\allowbreak{}set}}%
\LeanDef{810}{theorem, with a note}{\LeanLink{LTIntRelease/AppendixC/Section02.lean\#L39}{coefficient\_\allowbreak{}image\_\allowbreak{}of\_\allowbreak{}causal\_\allowbreak{}mixing}}%
\LeanDef{811}{theorem}{\LeanLink{LTIntRelease/AppendixC/Section02.lean\#L100}{completeness\_\allowbreak{}of\_\allowbreak{}the\_\allowbreak{}causal\_\allowbreak{}coefficient\_\allowbreak{}space}}%
\LeanDef{812}{theorem}{\LeanLink{LTIntRelease/AppendixC/Section08.lean\#L12}{reduction\_\allowbreak{}of\_\allowbreak{}vertices}}%
\LeanDef{814}{theorem}{\LeanLink{LTIntRelease/AppendixF/Section03.lean\#L26}{different\_\allowbreak{}visit\_\allowbreak{}frequencies}}%
\LeanDef{815}{theorem}{\LeanLink{LTIntRelease/AppendixG/Section01.lean\#L15}{writing\_\allowbreak{}on\_\allowbreak{}a\_\allowbreak{}finite\_\allowbreak{}set}}%
\LeanDef{816}{theorem}{\LeanLink{LTIntRelease/AppendixG/Section01.lean\#L33}{rank\_\allowbreak{}on\_\allowbreak{}natural\_\allowbreak{}prefixes}}%
\LeanDef{817}{theorem}{\LeanLink{LTIntRelease/AppendixG/Section01.lean\#L70}{nontrivial\_\allowbreak{}minor}}%
\LeanDef{819}{theorem}{\LeanLink{LTIntRelease/AppendixG/Section02.lean\#L21}{finite\_\allowbreak{}chain\_\allowbreak{}of\_\allowbreak{}operators}}%
\LeanDef{820}{theorem}{\LeanLink{LTIntRelease/AppendixG/Section03.lean\#L17}{residual\_\allowbreak{}observation}}%
\LeanDef{823}{theorem}{\LeanLink{LTIntRelease/AppendixG/Section03.lean\#L44}{ambiguity\_\allowbreak{}of\_\allowbreak{}normalization}}%
\LeanDef{824}{theorem}{\LeanLink{LTIntRelease/AppendixG/Section03.lean\#L59}{continuation\_\allowbreak{}and\_\allowbreak{}type}}%
\LeanDef{825}{theorem}{\LeanLink{LTIntRelease/AppendixG/Section03.lean\#L76}{simultaneous\_\allowbreak{}protection}}%
\LeanDef{826}{theorem}{\LeanLink{LTIntRelease/AppendixG/Section03.lean\#L94}{recognition\_\allowbreak{}by\_\allowbreak{}tests}}%
\LeanDef{827}{theorem, with a note}{\LeanLink{LTIntRelease/AppendixG/Section03.lean\#L114}{preservation\_\allowbreak{}of\_\allowbreak{}recognition}}%
\LeanDef{828}{theorem}{\LeanLink{LTIntRelease/AppendixG/Section03.lean\#L145}{step\_\allowbreak{}of\_\allowbreak{}divergence}}%
\LeanDef{829}{theorem}{\LeanLink{LTIntRelease/AppendixG/Section03.lean\#L175}{first\_\allowbreak{}access\_\allowbreak{}to\_\allowbreak{}old\_\allowbreak{}memory}}%
\LeanDef{830}{theorem}{\LeanLink{LTIntRelease/AppendixG/Section04.lean\#L19}{group\_\allowbreak{}intervention}}%
\LeanDef{831}{theorem}{\LeanLink{LTIntRelease/AppendixG/Section04.lean\#L51}{reading\_\allowbreak{}accuracy\_\allowbreak{}forces\_\allowbreak{}rank}}%
\LeanDef{833}{theorem}{\LeanLink{LTIntRelease/AppendixG/Section04.lean\#L79}{information\_\allowbreak{}about\_\allowbreak{}the\_\allowbreak{}role}}%
\LeanDef{834}{theorem}{\LeanLink{LTIntRelease/AppendixG/Section04.lean\#L110}{exact\_\allowbreak{}lower\_\allowbreak{}bound\_\allowbreak{}for\_\allowbreak{}known\_\allowbreak{}distances}}%
\LeanDef{835}{theorem}{\LeanLink{LTIntRelease/AppendixG/Section04.lean\#L140}{recovery\_\allowbreak{}of\_\allowbreak{}the\_\allowbreak{}joint\_\allowbreak{}distribution}}%
\LeanDef{837}{theorem}{\LeanLink{LTIntRelease/AppendixG/Section04.lean\#L177}{cost\_\allowbreak{}of\_\allowbreak{}substitution}}%
\LeanDef{838}{definition}{\LeanLink{LTIntRelease/AppendixG/Section05/Lemmas.lean\#L23}{entropyBits}, \LeanLink{LTIntRelease/AppendixG/Section05/Lemmas.lean\#L26}{OneRole}, \LeanLink{LTIntRelease/AppendixG/Section05/Lemmas.lean\#L34}{PortCode}, \LeanLink{LTIntRelease/AppendixG/Section05/Lemmas.lean\#L120}{twoBlockNLL}}%
\LeanDef{839}{theorem}{\LeanLink{LTIntRelease/AppendixG/Section05.lean\#L18}{transmitted\_\allowbreak{}across\_\allowbreak{}the\_\allowbreak{}boundary}}%
\LeanDef{840}{theorem}{\LeanLink{LTIntRelease/AppendixG/Section05.lean\#L59}{price\_\allowbreak{}of\_\allowbreak{}separate\_\allowbreak{}responses}}%
\LeanDef{841}{theorem}{\LeanLink{LTIntRelease/AppendixG/Section05.lean\#L112}{joint\_\allowbreak{}distinction}}%
\LeanDef{842}{theorem}{\LeanLink{LTIntRelease/AppendixG/Section05.lean\#L146}{queries\_\allowbreak{}to\_\allowbreak{}distinguish}}%
\LeanDef{843}{theorem}{\LeanLink{LTIntRelease/AppendixG/Section05.lean\#L191}{merging\_\allowbreak{}of\_\allowbreak{}addresses}}%
\LeanDef{844}{theorem}{\LeanLink{LTIntRelease/AppendixG/Section05.lean\#L222}{two\_\allowbreak{}attention\_\allowbreak{}blocks}}%
\LeanDef{845}{theorem}{\LeanLink{LTIntRelease/AppendixG/Section05.lean\#L266}{training\_\allowbreak{}in\_\allowbreak{}a\_\allowbreak{}finite\_\allowbreak{}class\_\allowbreak{}of\_\allowbreak{}trees}}%
\LeanDef{846}{theorem}{\LeanLink{LTIntRelease/AppendixH/Section01.lean\#L16}{algebraic\_\allowbreak{}selection\_\allowbreak{}formulas}}%
\LeanDef{847}{definition}{\LeanLink{LTIntRelease/AppendixH/Section02/Definitions.lean\#L16}{cacheMeasure}, \LeanLink{LTIntRelease/AppendixH/Section02/Definitions.lean\#L19}{valueMeasure}, \LeanLink{LTIntRelease/AppendixH/Section02/Definitions.lean\#L22}{cacheD} \LeanRow{847}{and 2 more}}%
\LeanDef{848}{theorem, with a note}{\LeanLink{LTIntRelease/AppendixH/Section02.lean\#L18}{identification\_\allowbreak{}of\_\allowbreak{}the\_\allowbreak{}measures}}%
\LeanDef{849}{theorem, with a note}{\LeanLink{LTIntRelease/AppendixH/Section03.lean\#L14}{differences\_\allowbreak{}of\_\allowbreak{}normalized\_\allowbreak{}reads}}%
\LeanDef{850}{theorem, with a note}{\LeanLink{LTIntRelease/AppendixH/Section03.lean\#L85}{transfer\_\allowbreak{}of\_\allowbreak{}the\_\allowbreak{}estimate\_\allowbreak{}to\_\allowbreak{}the\_\allowbreak{}contrast}}%
\LeanDef{851}{theorem}{\LeanLink{LTIntRelease/AppendixH/Section04.lean\#L17}{preservation\_\allowbreak{}of\_\allowbreak{}separate\_\allowbreak{}roles}}%

\begin{document}
\NewCommandCopy{\LTIntCite}{\cite}
\ExplSyntaxOn
\clist_new:N \l_ltint_keys_clist
\cs_new_protected:Npn \ltint_cite:nn #1#2
  { \IfNoValueTF{#2}{\LTIntCite{#1}}{\LTIntCite[#2]{#1}} }
\RenewDocumentCommand{\cite}{o m}
  {
    \group_begin:
    \clist_clear:N \l_ltint_keys_clist
    \clist_map_inline:nn {#2}
      {
        \str_case:nnF {##1}
          {
            {p03-geiger2023}  {\clist_put_right:Nn \l_ltint_keys_clist {p03b-geiger2025}}
            {p03-rosario2026} {\clist_put_right:Nn \l_ltint_keys_clist {p03b-freytes2026v4}}
            {p01-cover2006}   {\clist_put_right:Nn \l_ltint_keys_clist {p00-cover2006elements}}
            {c5-kadu}         {\clist_put_right:Nn \l_ltint_keys_clist {p03b-kadu2026}}
          }
          {\clist_put_right:Nn \l_ltint_keys_clist {##1}}
      }
    \exp_args:NV \ltint_cite:nn \l_ltint_keys_clist {#1}
    \group_end:
  }
\ExplSyntaxOff
\LTIntPrintTitle
\phantomsection
\addcontentsline{toc}{section}{\abstractname}
\begin{abstract}
We establish conditions under which a causal transformer, trained
to predict the next token, reproduces in its computations
the hierarchy of semantic operations of a language. One and the same semantic pattern
may enter into various patterns of higher order.
In the network, this relation corresponds to the reuse
of an intermediate result already obtained.

This correspondence is described by two homomorphisms. The first relates
the construction of linguistic expressions to the formation of semantic units,
the second --- semantic units to invariants of the internal representations of the
transformer. Matching the algebra of ensembles of semantic patterns
with the algebra of actions of functional ensembles of the network makes it possible to establish
which internal structures serve as carriers of meaning and how the network
uses them in subsequent operations.

We establish conditions under which training to predict the next
token contributes to a decrease of the homomorphism defect. They relate
the cost advantage of reusing semantic units
to the sensitivity of internal operations to changes of the weights and to
the direction of the training signal. We also show that the cost
advantage alone is not sufficient
for such a relation to arise.

For full gradient descent on the expected risk, we obtain an upper
bound on the total homomorphism defect over the whole course of training on a prescribed
finite trial catalog with positive weights. In this sum, the defect
at each step is weighted by the saving at the same step.
The bound implies that, for every sequence of operations
of positive weight, the homomorphism defect tends to zero if
the saving on this sequence stably exceeds some
positive quantity.

Under full coverage of the operations considered and preservation in the limit of semantic distinctions,
admissibility of operations, shared roles, and actual
transfer of values, the approximate correspondence becomes asymptotically
exact. We call such a homomorphism \emph{accommodative},
since it arises in the course of the accommodation of the transformer ---
the restructuring of its ways of computing under the action of training.
\end{abstract}

\LTIntPrintKeywords
\clearpage
\phantomsection
\addcontentsline{toc}{section}{Abbreviations}
\section*{Abbreviations}

\subsection*{Architecture and computation}
\begin{longtable}{@{}p{0.18\linewidth}p{0.78\linewidth}@{}}
BERT & Bidirectional Encoder Representations from Transformers\\
BOS, EOS & beginning of sequence, end of sequence: special tokens marking the beginning and the end of a sequence\\
GQA & grouped-query attention: attention with groups of queries\\
MQA & multi-query attention: attention with keys and values shared among several query heads\\
FFN & feed-forward network: fully connected feed-forward network\\
RMS & root mean square\\
RMSNorm & root-mean-square normalization\\
LayerNorm & layer normalization\\
RoPE & rotary position embedding: rotary positional encoding\\
ReLU & rectified linear unit: rectifier function\\
SiLU & sigmoid linear unit: sigmoid-modulated linear function\\
SwiGLU & Swish-gated linear unit: linear unit with Swish gating\\
FLOPs & floating-point operations: number of floating-point operations\\
\end{longtable}

\subsection*{Training, probability, and analysis}
\begin{longtable}{@{}p{0.18\linewidth}p{0.78\linewidth}@{}}
GD & gradient descent\\
NLL & negative log-likelihood\\
NTK & neural tangent kernel\\
KL & Kullback--Leibler divergence\\
TV & total variation distance\\
TC & total correlation\\
ANOVA & analysis of variance and the corresponding decomposition of functions\\
LEACE & least-squares concept erasure: concept erasure by the method of least squares\\
\end{longtable}

\subsection*{Mathematical notation}
\begin{longtable}{@{}p{0.18\linewidth}p{0.78\linewidth}@{}}
$GL(d)$ & the general linear group of dimension $d$\\
$O(d)$ & the orthogonal group\\
$\|\cdot\|_{\rm HS}$ & the Hilbert--Schmidt norm\\
$\|\cdot\|_F$ & the Frobenius norm\\
$\|\cdot\|_{\rm op}$ & the operator norm\\
\end{longtable}

\noindent Locally introduced symbols, indices, and notation of the grammar are defined in the corresponding statements.

\section*{Main Notation}

The tables collect the notation that occurs in several chapters and has the same meaning throughout. Notation introduced for a single chapter or a single statement is defined in place. Letters that denote different objects in different chapters, for example $\sigma$, $L$, $R$, $P$ and $D$, are not included in the tables: their meaning is stated at the first use in each chapter.

\subsection*{Computation of the transformer}
\noindent
\begin{tabular}{@{}>{\raggedright\arraybackslash}p{0.22\linewidth}>{\raggedright\arraybackslash}p{0.47\linewidth}>{\raggedright\arraybackslash}p{0.25\linewidth}@{}}
\hline
Notation & Meaning & Where defined\\
\hline
$\theta$ & the set of parameters of an instance, the same at all steps and for all input lengths & Definitions~\ref{ltint:p00:f01} and~\ref{ltint:p00:boundary}\\
$X_{\ell,n}$ & the space of the complete state at the boundary~$\ell$ for input length~$n$ & Definition~\ref{ltint:p00:boundary}\\
$E_{\ell,i,n}$; in Chapter~\ref{p03a:chapter} $E_{\ell,j}$ & the space of live arguments of a position at the boundary~$\ell$ & Definitions~\ref{ltint:p00:boundary} and~\ref{p03a:d1}\\
$x_\ell$ & the complete state at the boundary~$\ell$ & Definition~\ref{ltint:p00:boundary}\\
$D_\theta$ & the derivative with respect to the parameters & Definition~\ref{ltint:p00:src:a01:def:jacobians}\\
\hline
\end{tabular}

\subsection*{Probability laws}
\noindent
\begin{tabular}{@{}>{\raggedright\arraybackslash}p{0.22\linewidth}>{\raggedright\arraybackslash}p{0.47\linewidth}>{\raggedright\arraybackslash}p{0.25\linewidth}@{}}
\hline
Notation & Meaning & Where defined\\
\hline
$\operatorname{TV}(p,q)$ & the total variation $\tfrac12\sum_a|p_a-q_a|$ & Definition~\ref{ltint:p00:tv-kl}\\
$\operatorname{KL}(p\Vert q)$; in Chapters~\ref{c4:chapter}--\ref{sec:ltint-semantic-invariants} also $D(p\Vert q)$ and $D_{\rm KL}$ & the relative entropy & Definitions~\ref{ltint:p00:tv-kl} and~\ref{c4:r-info}\\
\hline
\end{tabular}

\subsection*{Algebra of the language}
The index $q$ in this table denotes a type from the set of types of the signature (Definition~\ref{p01:signature}).

\medskip
\noindent
\begin{tabular}{@{}>{\raggedright\arraybackslash}p{0.22\linewidth}>{\raggedright\arraybackslash}p{0.47\linewidth}>{\raggedright\arraybackslash}p{0.25\linewidth}@{}}
\hline
Notation & Meaning & Where defined\\
\hline
$C_q$ & the carrier of type~$q$, that is, the set of admissible configurations of this type; in the algebra of contents $C_q=S_q$ & Definitions~\ref{p01:signature} and~\ref{p01:unit}\\
$X_q$ & the set of syntactic configurations (parses) of type~$q$ & Definition~\ref{p01:d07}\\
$\approx_q$ & the contextual equivalence on $C_q$ & Definition~\ref{p01:d08}\\
$\mathcal K_q$ & the set of contexts with input~$q$ in the system of contexts & Definition~\ref{p01:d15}\\
$L_q=C_q/{\approx_q}$ & the quotient structure: the classes of contextual equivalence of type~$q$ & Definition~\ref{p01:d16}\\
$P_q$ & the signature: the collection of observations of an element over the contexts from $\mathcal K_q$; the external signature of a manifestation equals $P(x)=P_q(s(x))$ & Definitions~\ref{p01:d16} and~\ref{ltint:p06:g6-01}\\
$[s]$, $(q,[s])$ & the class of the content~$s$ with respect to the relation $\approx_q$; the semantic unit & Definition~\ref{p01:unit}\\
\hline
\end{tabular}

\subsection*{Observations and training}
\noindent
\begin{tabular}{@{}>{\raggedright\arraybackslash}p{0.22\linewidth}>{\raggedright\arraybackslash}p{0.47\linewidth}>{\raggedright\arraybackslash}p{0.25\linewidth}@{}}
\hline
Notation & Meaning & Where defined\\
\hline
$E_f$; in Chapter~\ref{sec:ltint-semantic-invariants} $K_f$ & the equality relation of the values of the observation~$f$ & Definition~\ref{p03b:d-observation}\\
$\mathcal A(f)$ & the algebra of the quotient: the real-valued functions that are constant on the classes of equality of the values of~$f$ & Definition~\ref{p03b:d-observation}\\
$L_N$ & the natural excess risk & Definition~\ref{c4:r-natural-risk}\\
$V_N$ & the natural functional variability & Definition~\ref{c4:r-natural-risk}\\
$D_N$ & the natural quadratic error & Definition~\ref{c4:r-natural-risk}\\
$B_{\rm act}$ & the weighted sum of squares of the differences between the actual responses on a mixed history and on its natural support & Theorem~\ref{c4:alg-E11}\\
\hline
\end{tabular}

\subsection*{References to the Lean code}
The results of the paper are formalized in Lean~4. At the end of a formalized statement stands a line that begins with the word Lean and names its theorem or definitions in the code. Each name is a link to the code in the repository of the paper. If there are many definitions, the line names three of them, and the complete list is in the table of the repository, to which the word in parentheses leads. The words ``with a note'' mean that the table names a difference between the formal version and the text or a published result of other authors that enters the formal version as an explicit hypothesis. The comments in the code, in turn, give the number and the title of the statement. There is no Lean line at examples and remarks, at results of known mathematics, at the four numerical examples of Chapter~\ref{sec:p01}, and at definitions whose conditions are written out directly in the formal theorems or are not used in them.

\clearpage
\phantomsection
\addcontentsline{toc}{section}{Introduction}
\section*{Introduction}

Trained on texts, a transformer acquires information about the external world in the
form that language gives it. It is natural to suppose that the semantic structure
of the language itself is also reflected in the internal organization of the model. In what
does this similarity consist, and how can it be detected?

The proof of a theorem may occupy several pages. To use
it in another proof, a single reference is sometimes enough. What was
the outcome of a long argument now serves as a premise of a new one.

Suppose that a transformer continues such a text. Will it use
the result already obtained, or will it derive it anew from the initial data?
In both cases the continuation may turn out to be the same. Even if we
know all the weights of the network and every intermediate result is available, it remains
to determine where and in what form the content of the premise is represented and how it
participates in the derivation.

In experiments with a BERT-based model, it has already been possible to trace how the network
performs individual steps of logical inference~\cite{c5-geiger}. In a large
language model, a two-step inference has also been traced. In answering the question about the capital of the
state in which Dallas is located, the model first forms an internal
representation of the intermediate conclusion ``Texas'' and then uses it as a
premise of the second step. If this representation is replaced by the representation of
California, the model names Sacramento~\cite{pci-lindsey2025biology}.
We are also interested in how this ability itself arises. Under what conditions does a transformer,
trained to predict the next token, acquire operations on meanings?

In Ulf Grenander's theory of patterns, a complex configuration may itself
become an element of a construction of higher order~\cite[Sec.~7.3]{grenander2007}.
Relying on this principle, we describe the hierarchy of semantic patterns of a language.

One and the same statement can be formulated in different ways. We judge the equivalence
of two formulations by whether one can be replaced by the other in subsequent
arguments. The notion of a \emph{semantic unit} is based on this idea of
interchangeability. Two contents of the same type represent one
semantic unit if, in each of the contexts considered, replacing
one by the other preserves both the admissibility of the operation and its result.

The converse situation is also possible. One and the same phrase admits different
interpretations. How we understand it also determines how we read
the next phrase. It also happens that only by the end of a story does the
meaning of its first lines become clear.
Therefore it is important for us to know which interpretations of individual fragments are compatible
with one another and how their probabilities change as the text unfolds.
To describe these dependencies, we consider ensembles of interrelated
semantic patterns and construct an algebra of operations on them.

The first of the two homomorphisms that we study in this work
maps linguistic expressions to semantic units. Each admissible
parse of an expression corresponds to a semantic unit, and a rule for constructing
an expression from parts corresponds to an operation on their meanings. The result of this operation
is the meaning of the whole. This is what the preservation of composition consists in.

The algebra of semantic units and its operations are given by the structure of the language.
The map itself is carried out by the transformer: while processing a text, it
forms semantic units and reuses them in subsequent operations. How, then,
are the relations between meanings reproduced inside a transformer?

The architecture determines the range of computations available to a transformer. In the course of
training, the network adapts to the regularities of the language. Under the influence of
prediction errors its weights change, and with them the ways of processing
text. We call such a restructuring of the ways of computing of a transformer
\emph{accommodation}.
The term is borrowed from Jean Piaget, who used it to denote the change of
established schemes of action under the influence of experience~\cite[pp.~6--7]{ltint-piaget1952}.

Why is it advantageous for the network, in the course of this restructuring, to use what it has
already learned? One and the same semantic relation enters into the composition of many
more complex patterns. Suppose the network can already recognize it.
To learn to use the ready result in a new context, it
may require a smaller change of weights than if it were learning
the entire computation anew. And by improving a general method of recognition,
the network can improve the prediction
in many contexts at once. We show how prediction errors in different
contexts jointly affect the same weights and under what conditions
training gives an advantage to the more economical way of computing.

To establish by what means the network performs semantic operations,
we needed to develop a mathematical theory of the causal transformer.
Several parts of the network may take part in a single operation at once. The same
parts in a different combination may perform an entirely different function. By tracing
how they interact, where they obtain their data, and where they pass the result,
we single out \emph{functional ensembles} and describe the algebra of their
joint actions.

The intermediate states of the network may differ substantially even
for equivalent formulations of one and the same theorem. We establish
under what conditions a \emph{semantic invariant} can be singled out in these states,
a quantity whose value is preserved under all equivalent
formulations and changes together with the meaning of the statement.

A functional ensemble can serve as the physical carrier of this value.
When the formulation changes, all the signals it transmits may change,
while the relation among them, from which the meaning
of the theorem is recovered, remains the same.

To establish whether the network uses this value in subsequent derivation,
we apply the substitution method. The representation of the premise
formed in the network is replaced by the representation of another admissible premise, keeping
all the data independent of it. The conclusion obtained by the network is compared
with the one that the same rule of inference gives under such a replacement.
In this work, consistent substitutions are specified as mathematical
trials. The study is theoretical and does not include an empirical
verification on a specific trained model.

The second homomorphism relates the semantic units to the internal
invariants of the transformer. Here the preservation of composition means that
the network, performing an operation on the internal representations of the parts, obtains
the representation of the whole. It can use this result at the
next step.

How accurately does the network preserve composition? Let us compare two results.
In one case, we determine the meaning of the whole by the rules of the language and find
its representation in the network. In the other, we take the internal representations of
the parts and trace what result the network itself obtains by performing
the corresponding operation on them.

After a finite number of training steps, these two results may
differ. The size of the discrepancy between them shows with what
accuracy the network reproduces the semantic operation. In this sense we
speak of an \emph{approximate homomorphism}. If the network has mastered only
part of the semantic relations, then the correspondence itself remains partial.

What happens to this discrepancy in the course of training? We prove
that, under the conditions formulated in this work, it tends to zero
for each of the operations considered. One of the essential conditions
is that the reuse of results already obtained
retains a cost advantage in the course of gradient training.
This advantage may decrease, but its sum over the training steps must
be infinite.

In the limit, the semantic relations themselves must also be preserved.
The network must distinguish meanings, take into account which combinations of them are admissible,
and preserve the semantic roles shared by different operations. If, by the meaning
of the subsequent argument, the result of the preceding step is required, the network
must actually use it. A correspondence
in which composition is preserved exactly in the limit we call an
\emph{asymptotic homomorphism}.

Let us return to our example. While the transformer is learning, the meaning of the proven
theorem and the rules for its application remain the same. Both the internal representation of the theorem
and the ways of using it may change. The relation
that we see in the text can be traced in the computation itself.
Just as a proven statement becomes a premise of a new argument,
so its internal representation becomes an argument of the next
operation.

Thus we return to the notion of accommodation borrowed from Piaget.
As the transformer masters the language, under the influence of training
the very ways of computing by which it recognizes
and combines meanings are restructured. It is in the course of this restructuring that the
asymptotic homomorphism between the semantic structures of the language
and the internal invariants of the transformer is formed. Therefore we call it an
\emph{accommodative homomorphism}.

\paragraph*{Structure of the paper.}
In Chapter~\ref{ltint:p00:section} we describe the components of the computation
of the causal transformer and their symmetries, and in Chapter~\ref{sec:p01}~--- the hierarchy
of linguistic patterns and operations on semantic units. We then determine which
properties of intermediate representations are preserved under admissible
transformations (Chapter~\ref{p03a:chapter}) and which of these properties are available
to subsequent operations of the network (Chapter~\ref{p03b:chapter}).

In Chapter~\ref{c4:chapter} we investigate what can be learned about the internal
computations of the transformer from the results of its training. In
Chapter~\ref{c5:chapter} we trace how the representation of
a semantic unit is formed in the network and under what conditions it is more economical to reuse it
than to compute the same value anew.

\begin{figure}[tbp]
\centering
\includegraphics[width=\textwidth]{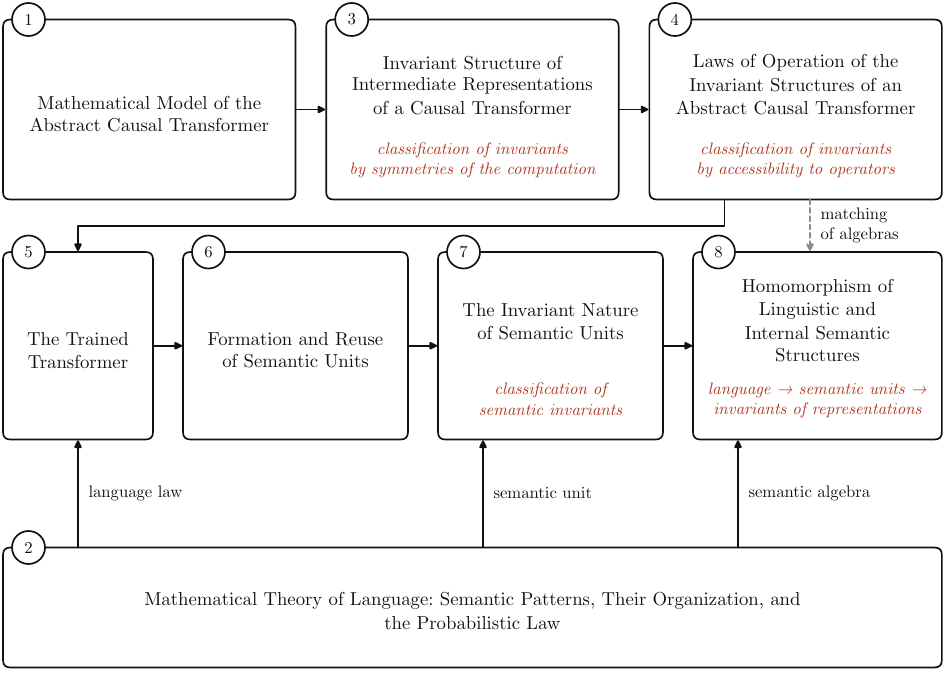}
\caption{Structure of the paper. The number in a circle is the chapter number;
arrows show which chapters each chapter builds on. Red labels name
the criterion by which invariants are classified in Chapters~3, 4 and~7 and the
chain of maps established in Chapter~8.}
\label{fig:map}
\end{figure}

In Chapter~\ref{sec:ltint-semantic-invariants} we single out the invariants
that satisfy the requirements on the representation and transmission of meaning. In
Chapter~\ref{sec:ltint-homomorphism} we prove the main theorem on the
accommodative homomorphism. The links between the chapters are shown in
Fig.~\ref{fig:map}.

In the conclusion we discuss how the study of internal invariants may help
to understand the organization of knowledge in neural models. Detailed proofs
are placed in the appendices.

\clearpage
\begingroup
\pdfbookmark[1]{\contentsname}{ltint.contents}
\small
\tableofcontents
\endgroup
\clearpage

\phantomsection
\addcontentsline{toc}{section}{Main results}
\section*{Main results}

We construct two transformers of the same architecture with identical weights
in the lower layers. For each beginning of a text under consideration, both models
predict the distribution of the next token exactly. In the constructed example,
a fixed projection of the logit table singles out a nonzero contrast.
Let us remove one and the same component of the internal
representation in both models and continue the computation, keeping the weights of each model.
In the first model the contrast disappears, and in the second it doubles.

The possibility of different responses to an intervention when the observations coincide
is known from the theory of causal models~\cite{c5-khanzadeh}. In our
example, both models attain the global minimum of the cross-entropy.
In a neighborhood of each of the two solutions there is an open
region of initial conditions from which gradient descent with a sufficiently
small constant step size converges to the exact solution with the same sign
of the intervention effect~(Theorem~\ref{c5:t153}).

This observation determines the formulation of the problem. Which properties of the internal
organization of a transformer can be derived from the structure of the language, the conditions
of training, and the attained accuracy of prediction?

\paragraph*{Two homomorphisms.}
We describe the language and the computation of the transformer independently of each other.
The mathematical model of the causal transformer in Chapter 1 is based
on the apparatus developed by the author in a parallel study
of the abstract transformer; the definitions and results needed for the present
work are presented here. For the causal transformer, we
establish under what conditions a consistent recoding of
intermediate states preserves the result of the entire computation~(Theorems~\ref{ltint:p00:src:a08:thm:compatibility}
and~\ref{ltint:p00:src:a01:thm:commute}).
On the side of the language, we rely on the classical view
of compositionality as a homomorphism of syntactic and semantic
algebras~\cite{kracht2006}.

The first homomorphism assigns a semantic unit to each admissible parse
of an expression. It is determined by the type of content and the class of interchangeable
contents~(Definition~\ref{p01:unit}, Theorem~\ref{p01:t06}, Proposition~\ref{ltint:p07:g2-01}).
For an ambiguous text, we take into account the joint distribution of
interpretations of its parts. If one semantic role enters into several
operations, then within each interpretation its value in all these
operations is the same~(Proposition~\ref{ltint:p07:g2-02}).
This map is carried out by the transformer: semantic units are formed
in it while it processes a text (Chapter~\ref{c5:chapter}), and under the conditions
of Theorem~\ref{ltint:p07:g2-03} the trained network reproduces the semantic
classes and the operations on them in its reactions.

The second homomorphism maps semantic classes to classes of their
internal realizations. On the verified domain, the operations on
realizations are given by actual computational segments of the
transformer with verified reads and transfer of writes.
To establish this correspondence, one needs to determine
which properties of representations are preserved under recoding, which
of them are available to computational operators, and which serve as carriers
of a given meaning. These three questions are answered by three classifications
of invariant structures.

\paragraph*{Basic classification.}
For twelve families of invariant structures, we indicate which
properties of representations are preserved under admissible transformations.
In studies of the symmetries of transformer parameters~\cite{p03-wang2026gauge}
and of the recovery of parameters from the external function~\cite{p03-konda2026},
nondegeneracy conditions play an essential role. We consider
intermediate states together with the operators that form
and read them, including the degenerate cases.

Theorem~\ref{p03a:t14} establishes how the design of the network affects
the possibility of a classification. Residual connections require a single linear
recoding at all residual boundaries of the diagram under consideration.
Normalization restricts the group of admissible recodings.
If this group is compact, the classes of diagrams can be distinguished by means of
invariant polynomials. If, however, all invertible linear
transformations are admitted, then under the conditions stated in the theorem the classes of
diagrams cannot be separated by a continuous invariant with values
in a Hausdorff space.

\paragraph*{Classification of accessible invariants.}
For the same twelve families and eight kinds of computational operations,
we find exact criteria by which one can determine which invariants
are recoverable from the result of the operation~(Theorem~\ref{p03b:b2-5}).
In the notation of this theorem, where $I$ is the classifier of a family,
and $R$ is the observation of the result of an actual operator, the general
criterion on the declared domain is $\mathcal A(I)\cap\mathcal A(R)$.
Tables~\ref{pci:tab:operator-matrix-1} and~\ref{pci:tab:operator-matrix-2}
in the main text of the chapter systematize the conditional specializations of the criterion
for each pair of a family and a contract. Their technical foundations are given
in Appendix~\ref{p03b:operator-matrix}.
Several operators may
jointly preserve a distinction that is inaccessible to each of them separately.
By the completeness theorem~\ref{p03b:b-full}, for a fixed graph,
given families of invariants, readers, and a domain of probes, the typed
system of accessible distinctions, their transformations, and admissible continuations
is unique up to isomorphism.

\paragraph*{Classification of semantic invariants.}
To each of the twelve families we apply one more criterion,
which is set by the language itself~(Section~\ref{p06:classification},
Appendix~\ref{p06:appendix}). A semantic invariant is preserved
under any equivalent replacement of the content. A sufficient carrier allows one
to recover all essential semantic distinctions and may contain
additional information. Sometimes the meaning is recovered only from
a collection of features, each of which taken separately changes
while the meaning is preserved.

Let $(u,v)$ range over the whole binary square, let the accessible
observation be $R=u$, and let the external signature be $P=v$.
Each class of $P$ contains both values of $u$, hence every
semantic invariant accessible through $R$ is constant. If the linguistic
task sets $P=u$, the same reader already distinguishes all the classes.

To establish how the network uses such a carrier, we apply
the method of substituting internal representations~\cite{c5-geiger,p03b-geiger2025}.
In the search for minimal computational circuits, restrictions
on admissible substitutions are essential~\cite{p06-hadad2026}. We establish
when a part of the ports at a chosen boundary of the computation is sufficient
for transmitting a value, and we determine the minimal number of such ports,
taking into account that some messages can be replaced only jointly
(Theorems~\ref{ltint:p06:g6-24} and~\ref{ltint:p06:g6-27}).
The resulting lower and upper bounds on the minimal size of a carrier
are sharp. Both are attained already in a one-block transformer~(Theorems~\ref{ltint:p06:g6-30}
and~\ref{ltint:p06:g6-31}).

\paragraph*{Formation and reuse of a semantic unit.}
When is a trained transformer forced to use a certain
distinction? Let us remove it simultaneously from all messages available to
subsequent operations. Nonlinear operations may
recover the lost distinction from other data. We obtain an
independent upper bound on such recovery. If the contrast required by the
language exceeds the sum of this bound and the prediction error,
the removal necessarily weakens the response in the direction of the original contrast.
The size of this excess gives a lower bound on the effect
(Theorems~\ref{c4:t171} and~\ref{c4:t172}).

The theorem on gradient contributions and their balance~\ref{c5:force-thm} shows
how prediction errors in all subsequent uses of a semantic
unit add up to a common training signal and under what conditions
their contributions cancel one another.
We establish under what conditions one can find the first step
of the computation at which the required distinction arises, and separate the contribution
of the value already obtained from its repeated recognition from the initial
data~(Proposition~\ref{c5:t154},
Theorems~\ref{c5:sk1}--\ref{c5:sk3}).

\paragraph*{Internal homomorphism.}
The internal homomorphism theorem~\ref{ltint:p07:g2-06} establishes
the passage from individual semantic operations to their compositions. If for
each operation the reading of the arguments, the formation of the result,
and its transfer to the next operation with preservation of the other needed
data have been verified, then the correspondence is preserved along the entire
sequence of computations under consideration. With full coverage of the generating operations
and their compositions, under the conditions of Theorem~\ref{p07:alg-A10}, the algebra of semantic
actions and the algebra of joint actions of functional ensembles
on the corresponding classes of states are isomorphic.

At the level of discrete semantic classes, composition may be preserved
exactly even in the presence of a nonzero error. For this, under the conditions of
Theorem~\ref{p07:alg-J6}, it suffices that the error be small
in comparison with the distance between the classes. The probabilities of individual
interpretations may in this case differ from those given by the language.

\paragraph*{Saving and accommodation.}
How does such a correspondence take shape in the course of training?
In~\cite{p07-an2026}, the homomorphism error is measured by means of
an auxiliary trainable operator, and the effect of including it
in the objective function is studied. We estimate how the accuracy of composition changes
in the actual computations of the transformer when gradient descent
minimizes the error of next-token prediction.

The cost of executing an operation and the cost of learning it play
different roles. For an already formed feature, we establish
when connecting a new recipient requires a smaller change of
weights than learning the whole computation anew~(Proposition~\ref{c5:rr-C}).
Even if it is cheaper to read a ready value than to compute
it again, the error of transmitting this value may persist
in the limit of training as well~(Proposition~\ref{ltint:p07:asym-64}).

We establish under what conditions a change of weights directed
at reducing the prediction error also contributes to reducing the
homomorphism defect~(Theorem~\ref{ltint:p07:asym-62}). The bound admits
a temporary deterioration of accuracy at individual steps. When the
conditions of the theorem hold, the homomorphism defect tends to zero for each
sequence of operations of positive weight under consideration,
on which the cost advantage of reuse
is stably maintained~(Corollary~\ref{ltint:p07:asym-63}).

\paragraph*{Main theorem on the accommodative homomorphism.}
In Theorem~\ref{ltint:p07:main-accommodation}, both maps
are considered together. The first preserves composition exactly
in passing from expressions to semantic units. For the second,
we establish how an asymptotically exact correspondence
between operations on meanings and actions on their internal representations
arises in the course of training.

If training is consistent with the decrease of the homomorphism defect,
and the saving from reuse that is minimal over the fixed catalog
has an infinite sum over the training steps, then the homomorphism
defect admits a nonincreasing upper bound tending
to zero. The saving may decrease in the course of training.
Under the conditions stated in the theorem for the verification of internal operations
and the separation of semantic classes, this conclusion extends
to each link of the computation, including the transfer of the result of one
operation as an argument of the next. The correspondence becomes
asymptotically exact, although the representations themselves and the ways of
transforming them may continue to change.

\clearpage
\phantomsection
\addcontentsline{toc}{section}{Theoretical background and prior work}
\section*{Theoretical background and prior work}

\subsection*{Theory of language}

``The meeting began'' is a complete statement. In the sentence
``The secretary reported that the meeting had begun,'' the entire content of this
statement occupies one place in a more complex construction.
The question ``What did the secretary report?'' can be answered both in two words
and by a detailed description of the event. In both cases the report enters
into a more complex pattern as a single whole.

In Ulf Grenander's general theory of patterns, the initial elements
of a construction are generators. The rules for connecting them determine the admissible
configurations, and a probability measure makes it possible to judge
which configurations occur more often~\cite{grenander1997}.
Particularly essential for us is the operation of abstraction
introduced by Grenander. A recurring configuration can be represented
by a new generator, and with its help patterns of the next
level can be built~\cite[Sec.~7.3]{grenander2007}.

But how do we recognize that we face the same semantic pattern if
both the words and the way they are connected have changed? The phrases
``The report immediately preceded the debate'' and ``The debate began
right after the report'' differ even in the order in which the events are mentioned.
Nevertheless, every inference about the sequence of events that follows
from one formulation follows from the other as well.

In algebraic semantics, the principle of compositionality is expressed by
a homomorphism between the algebra of the construction of expressions and the algebra of
their meanings. Partial operations make it possible to take into account
which combinations of arguments are admissible~\cite{kracht2006}.
To determine which contents may be regarded as one meaning,
we trace their further use. If two contents
of the same type are interchangeable in all the contexts under consideration
while preserving admissibility and the result, they belong to the same
class. Together with the type, this class determines a semantic unit.
The first homomorphism assigns such a unit to each admissible parse
of an expression, and to each rule for constructing an expression ---
the corresponding operation on the meanings of its parts.

\subsection*{Economics of learning and accommodation}

Trained to predict the next token, a transformer encounters the same semantic relations
again and again in different contexts.
Why can learning in one context facilitate mastering another?

Rumelhart, Hinton, and Williams showed how, under error
backpropagation, representations of the features essential for the task are formed
in the hidden layers of a network~\cite{c5-rumelhart}.
Lippl and Lindsey studied the reuse of features
in learning several tasks. For diagonal linear networks
and networks with one hidden layer and ReLU activation, they showed how
the character of this reuse depends on whether the network learns the
tasks simultaneously or sequentially~\cite{p07-lippl2024}.

For a one-layer attention model with a linear output head,
Li et al., under stated assumptions, derived how gradient
descent on the logarithmic loss separates tokens into groups with
different priorities and distributes probabilities within
a group~\cite[Theorem~2]{pci-li2024mechanics}.
This is one example of how the structure of the training data
determines the limiting computation. Here we pose a different question:
under what conditions does a learned relation become suitable for
actual reuse in new semantic operations
of a multilayer system.

One and the same linguistic pattern may enter into many patterns
of higher order. If the network can already recognize it, for
a new use it sometimes suffices to learn to pass the ready
value to the next operation. This may require a smaller
change of weights than learning the entire computation anew.
There is also an opposite effect. By improving a general method
of recognition, the network may improve the prediction in many contexts at once.

How does this benefit affect the course of training? The weights change under
the action of the prediction error. If similar changes of the shared weights are useful for different uses,
the contributions of these uses to the gradient
reinforce one another. Under opposite requirements they may
cancel each other. Thus arises a question central to the economics of
learning. Under what conditions does a link that is advantageous in executing
the computation also have an advantage in the process of learning it?

Observations of trained models show that reuse
does indeed occur. Merullo, Eickhoff, and Pavlick
compared the circuits by which the GPT-2 model solves two different tasks
and found that these circuits consist to a considerable extent of the same
attention heads~\cite{pci-merullo2024reuse}. Varma
and coauthors explain grokking, that is, generalization that sets in
much later than the memorization of the training examples, by the fact that the generalizing
circuit is more efficient than the memorizing one: it gives the same output at a smaller
parameter norm. In their setting, this advantage is realized through
weight regularization~\cite{pci-varma2023efficiency}. In our
setting there is no regularization, and training proceeds by full gradient
descent on the expected risk. The cost of reading a previously
formed value is compared with the cost of recomputing it,
and the conditions under which this difference determines the course of training
are formulated explicitly.

Rydel studies the identifiability of additive compositional
laws from training examples and the speed of learning them in linear
networks~\cite[Secs.~4.2--4.4]{pci-rydel2026spectral}. The sufficiency of
examples for determining a law and the time of its learning are different
questions. In our setting, to these is added the question of how
an internal operator actually uses a previously learned result.

Jean Piaget distinguished two interrelated processes. In assimilation,
an established scheme of action is applied to new experience. In
accommodation, under the influence of this experience the scheme
itself changes~\cite[pp.~6--7]{ltint-piaget1952}. This distinction makes it possible
to describe more precisely the training effect of interest to us. The network applies
a learned method of recognition in a new context. An error made
in this context may, in turn, change both the method of
recognition itself and the connections with those operations that use its
result. It is in such a restructuring that the accommodation of the
transformer manifests itself.

\subsection*{Algebras of ensembles}

Let us return to the story about the meeting. Suppose it is not yet clear from the text
who opened the meeting and who closed it. Each of these actions
could with equal probability have been performed by the chairman or by his deputy.
What is the probability that one and the same person opened and closed the meeting?

It may equal both one and zero. The same probabilities
for each role taken separately admit two extreme situations. In the first,
the whole meeting was conducted either by the chairman or by his deputy.
In the second, one opened the meeting and the other closed it.

In the probabilistic theory of syntactic analysis, already in computing
the probability of the beginning of a text, the various ways of
continuing it are taken into account~\cite{ltint-ladder-stolcke1995}. For semantic operations
it is also important to know which interpretations of individual fragments are compatible
with one another. In our example, the answer is determined entirely by the dependence
between the values of the two roles.

In the \emph{algebra of ensembles of semantic patterns}, each operation acts
on joint interpretations. In each of them it forms a result
and preserves the values of the roles that will still be needed. If one
role enters into several operations, all of them receive the same
value of it. The probability of each result is composed
of the probabilities of those interpretations that lead to it.
Therefore, even after several operations, one can trace how the inference
depends on the original ambiguity of the text.

What corresponds to this algebra inside a transformer? Already in simple
models of neural networks, the representations of different features may
overlap~\cite{p06-elhage2022}. In a transformer, several
network elements may jointly perform one operation, and one and the same
element may take part in different operations. To single out
a \emph{functional ensemble}, we establish how and under what
conditions these elements take part in performing a common function,
where they obtain their data, and how the result of their work is used.

The possibility of recovering a value from the state of the network leaves
open the question of whether the network itself uses it. In studies of
causal abstraction, this question is addressed by means of substitutions of
intermediate representations~\cite{c5-geiger,p03b-geiger2025}.
Suppose that from the subsequent story it became known who opened
and who closed the meeting. If an independent replacement of the first role is admissible,
we change in the network the already formed representation of who opened
the meeting, keeping the information about who closed it. One can check
whether the answer of the network to our question changes together with this replacement.

In the \emph{algebra of actions of functional ensembles}, two actions
are joined when the result of the first serves as an argument of the second.
All the other data needed for
the subsequent computation must then be preserved. Different ways of representing one semantic
unit may turn out to be equivalent for all subsequent computations.
Comparing such realizations,
we determine what is preserved in them under recoding, what is accessible to
the operators of the network, and what preserves precisely those distinctions that are
essential for the language. These three questions are answered by three classifications
of invariants.

Shai et al. compare a joint representation of latent
factors with their representation in separate orthogonal subspaces.
Under conditional independence of the factors, the latter can preserve
predictive information at a lower dimension;
a violation of independence gives rise to a tradeoff between dimension
and accuracy~\cite[Secs.~2.4--3]{pci-shai2026factored}.
In our classification, what is essential is not orthogonality in itself,
but the accessibility of an invariant to an actual computation, including under
joint use of dependent semantic parts.

Jacob Andreas proposed to assess the compositionality of learned
representations by how accurately one can recover
the representation of a whole by successively combining the representations of the parts
along a parse tree~\cite{ltint-andreas2019}. An and Du measure
the composition error with an auxiliary trainable operator and study
training with the composition error added to the cross-entropy~
\cite[Secs.~3.2 and~3.4.1]{p07-an2026}. Wang et al., on
a transformer with a repeatedly applied block, separately test
whether an intermediate result can be decoded and whether it works
when read at the next step. In this setting they also
assess additional conditions of training on hidden states~
\cite[Sec.~6.1, App.~E.3]{c5-wang}.

Pruthi et al. show on tasks of sequential
composition that coincidence of finite maps and differences in
the coverage of modules by training and test examples can substantially
distort the estimate of generalization~\cite[Secs.~3.1--3.2, 5]{pci-pruthi2026equivalence}.
Therefore an identical prediction does not in itself indicate
that two sequences are realized in one and the same
way. We separately verify the reading, the transfer, and the joint
actions of the internal operators; these requirements are included in
the conditions of our result on composition.

For our trials, the initial semantic operations are set by the language.
Substitutions from the theory of causal abstraction make it possible to verify
how the transformer's own computational segment reads the
transferred write and forms the result~\cite[Sec.~2.5]{p03b-geiger2025}. The error of these
operations we estimate along gradient training
on next-token prediction.

The first homomorphism is set by the language. The second, relating semantic
units to internal invariants, takes shape in the course of training.
At each finite training step the correspondence may be partial and approximate.
We establish under what conditions a decrease of the prediction error
also contributes to a decrease of the homomorphism defect. Under these conditions, for
each sequence of operations of positive weight on which
the cost advantage of reuse is stably maintained,
the homomorphism defect tends to zero.
The representations themselves and the ways of transforming them may meanwhile
continue to change.

The idea of a family of maps that preserve operations ever more accurately
is known in the theory of operator algebras under the name of asymptotic
homomorphism~\cite[p.~210, Definition~4.1.3]{p07-shtern2007}.
In our case, such a correspondence further requires that in the limit
the semantic distinctions, the admissibility of operations, the shared roles,
and the actual transfer of values be preserved.

Thus the recurrence of linguistic patterns has two sides.
In language, it allows one and the same meaning to enter into many
more complex constructions. In training, each such use
may influence how the network recognizes this meaning and passes it
on. When, in the course of this restructuring, the joint actions
of functional ensembles reproduce ever more accurately the operations on
the ensembles of semantic patterns, and the stated limiting
conditions hold, we speak of an \emph{accommodative homomorphism}.

\section{Mathematical Model of the Abstract Causal Transformer}
\label{ltint:p00:section}

To investigate the internal organization of a transformer, we must first
learn to describe mathematically the computations that take place in it.
Such a description should be general enough to cover the various
architectural realizations of transformers, and at the same time detailed
enough to allow us to study the operation of individual components of the
computation and their interaction.

Suppose that we have stopped a transformer in the middle of a computation.
What must be stored in order to resume the computation later
from the same place? The answer to this seemingly simple question leads
us to the notion of the complete state of the evaluator.

The symmetries of the components of the computation of a transformer admit
transformations of intermediate representations that preserve the result
of the computation. We study these symmetries and the conditions for their compatibility.
The results obtained will serve as the basis for the study of the invariant
structure of the internal representations of a transformer in the third chapter.

Finally, we can modify one of the intermediate results
and trace how this modification affects the further course
of the computation. In this way we obtain the possibility of studying
the actual role of individual internal representations in the operation of
a transformer.

In this chapter we construct a mathematical model of a transformer
and develop the tools necessary for such a study.
In the next chapter we turn to the mathematical description of the very
subject of its training~--- language.

\subsection{The Abstract Causal Evaluator}
\label{ltint:p00:profile}

This section introduces the abstract causal evaluator, a general mathematical model of the computation performed by a transformer. First, an architecture profile and an instance of the model are specified (Definition~\ref{ltint:p00:f01}). Then the computation of an instance is divided into successive steps, and the complete state between steps is introduced (Definition~\ref{ltint:p00:boundary}); Lemma~\ref{ltint:p00:composition} describes where the composition of steps is defined. After that, dependence of a step, causality, and prefix consistency are introduced (Definitions~\ref{ltint:p00:causality} and~\ref{ltint:p00:prefix}), together with three ways of connecting steps (Definition~\ref{ltint:p00:connections}). Proposition~\ref{ltint:p00:f02} shows that causality and prefix consistency are preserved under these connections.

Throughout, we consider finite computations in exact real arithmetic.

The architecture of a transformer determines which operators make up the computation and how they are arranged, while training selects the values of the parameters. The following definition separates these two parts: the architecture corresponds to a profile, and a profile with chosen parameters corresponds to an instance.

\begin{definition}[Architecture profile and instance]\label{ltint:p00:f01}
An \emph{architecture profile}~$\sigma$ specifies:
\begin{itemize}
 \item a finite token alphabet~$\mathcal A$;
 \item a maximal context length~$C_\sigma$;
 \item a \emph{computation graph}, that is, a finite directed acyclic graph whose vertices are operators and whose edges are the values passed between them; each vertex is assigned an operator type;
 \item the dimensions of the \emph{interfaces}, that is, of the input and output spaces of each vertex of the graph;
 \item masks specifying the values of which positions each position may read;
 \item \emph{positional rules}, that is, the way in which the position number enters the computation;
 \item a scheme of parameter storage and sharing, that is, a specification of which operators use the same parameters.
\end{itemize}
For a fixed profile, the admissible values of the continuous parameters form a set
\[
 \Theta_\sigma\subseteq\mathbb R^{P_\sigma},
\]
where $P_\sigma$ is the number of independent real parameters of the profile.

An \emph{instance of the abstract transformer} is specified by a profile~$\sigma$ and one set of parameters $\theta\in\Theta_\sigma$, common to all input lengths $n\le C_\sigma$. Together they determine the input map, the sequence of computation steps (Definition~\ref{ltint:p00:boundary}), and the output readout.
\end{definition}

Discrete changes of the profile, for example a change in the number of steps or in the dimensions, are not directions of differentiation: derivatives with respect to the parameters are taken only within the set~$\Theta_\sigma$. The components of the computation that may enter a profile are described in Section~\ref{ltint:p00:mechanisms}. Not every abstract map is declared realizable in a given profile.

\begin{example}
The profile of an ordinary decoder transformer specifies the token vocabulary, the context length, the number of blocks, the number of attention heads and the dimensions of the hidden states, the causal attention mask, the positional encoding, the kinds of normalization and nonlinearity, and, for instance, the use of one embedding matrix at the input and at the output. An instance of this profile is the same architecture with concrete values of all weights.
\end{example}

To follow the course of the computation, it is divided into successive steps. The computation can be stopped between steps and then continued, provided that all already computed quantities that will be needed later are stored. These quantities form the complete state at the boundary between steps.

\begin{figure}[tbp]
\centering
\includegraphics[width=\textwidth]{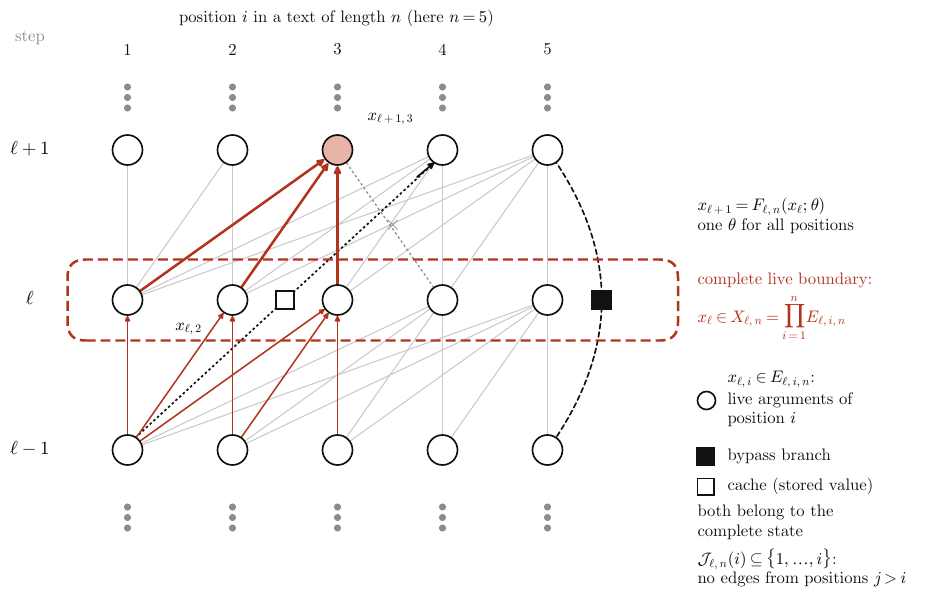}
\caption{Computation grid of the abstract causal evaluator. A node is the state of a position at a boundary between steps; edges come only from positions $j\le i$. The dashed band is the complete live boundary~$\ell$: besides the nodes of this boundary it contains the bypass branch and the cache.}
\label{fig:grid}
\end{figure}

\begin{definition}[Computation steps and the complete live boundary]\label{ltint:p00:boundary}
Let an instance process an input of length~$n$, $1\le n\le C_\sigma$. Order the vertices of the computation graph so that each vertex comes after all the vertices from which it receives values, and divide the computation into $L$ successive \emph{steps} numbered $\ell=0,\ldots,L-1$. The place before step~$\ell$ is called \emph{boundary}~$\ell$, and the place after the last step is called boundary~$L$.

An argument is called \emph{live} at boundary~$\ell$ if it has been computed before this boundary and is used by at least one of the subsequent steps or by the output readout. A \emph{bypass branch} is a value that is passed around a step, as in a residual connection. Boundary~$\ell$ is called a \emph{complete live boundary} if the state at it contains all arguments that are live at it, including bypass branches, stored values, and the cache, if they are used. The state at a complete live boundary is called the \emph{complete state}. The steps and the complete states are written as follows:
\begin{align*}
 X_{\ell,n}&=\prod_{i=1}^n E_{\ell,i,n} &&\text{--- the space of the complete state},\\
 F_{\ell,n}&:U_{\ell,n}\subseteq X_{\ell,n}\times\Theta_\sigma\longrightarrow X_{\ell+1,n} &&\text{--- step $\ell$},\\
 x_{\ell+1}&=F_{\ell,n}(x_\ell;\theta),\qquad 0\le\ell<L &&\text{--- the transition through a step}.
\end{align*}
Here
\begin{itemize}
 \item $L$ is the number of steps of the chosen division;
 \item $E_{\ell,i,n}$ is the finite-dimensional real space of live arguments of position~$i$ at boundary~$\ell$;
 \item $X_{\ell,n}$ is the space of the complete state at boundary~$\ell$;
 \item $x_\ell=(x_{\ell,1},\ldots,x_{\ell,n})\in X_{\ell,n}$ is the complete state at boundary~$\ell$, and $x_{\ell,i}\in E_{\ell,i,n}$ is its component at position~$i$;
 \item $U_{\ell,n}$ is the domain of admissible pairs of a state and parameters;
 \item $\theta\in\Theta_\sigma$ is the set of parameters of the instance, the same at all steps and lengths.
\end{itemize}
Arguments not attached to a single position, as well as external data and parameters not included in the state, are accounted for as separately declared arguments (Fig.~\ref{fig:grid}).
\end{definition}

The division into steps is a matter of choice: a step may be an entire transformer block or a part of it, for example an attention layer. Therefore the state spaces at different boundaries may differ. The term ``live argument'' is borrowed from live-variable analysis in compiler theory.

\begin{example}
In an ordinary transformer it is convenient to take blocks as steps. Then the complete state at a boundary between blocks consists of the hidden states of all positions. If the boundary passes inside a block, after the attention layer and before the addition with the residual connection, then the complete state contains both the output of the attention layer and the input of the block: the latter is still needed by the residual connection as a bypass branch. In text generation with a cache of keys and values, the complete state also contains this cache.
\end{example}

The composition of steps is not defined on all pairs of a state and parameters: the result of each step must fall into the domain of admissible pairs of the next step. The following lemma describes the domain on which the composition is defined.

\begin{lemma}[Domain of the composition]\label{ltint:p00:composition}
The composition of steps $F_{L-1,n}\circ\cdots\circ F_{0,n}$ is defined on those initial pairs $(x_0,\theta)$ for which all subsequent steps are admissible.
\begin{enumerate}
 \item If all domains $U_{\ell,n}$ are open and all steps are continuous, then the domain of the composition is open.
 \item If, in addition, the steps are jointly $C^1$-smooth in the state and the parameters, then the composition is also $C^1$-smooth.
\end{enumerate}
\end{lemma}
\begin{proof}
Denote by $G_\ell(x,\theta)=(F_{\ell,n}(x;\theta),\theta)$ the extended step: it carries the parameters over unchanged and is continuous on~$U_{\ell,n}$. Put $D_0=U_{0,n}$ and
\[
 D_{\ell+1}=\bigl\{p\in D_\ell:(G_\ell\circ\cdots\circ G_0)(p)\in U_{\ell+1,n}\bigr\},\qquad 0\le\ell<L-1.
\]
The set $D_{L-1}$ is the domain of the composition. If $D_\ell$ is open, then the map $G_\ell\circ\cdots\circ G_0$ is continuous on~$D_\ell$, and $D_{\ell+1}$, being the preimage of the open set $U_{\ell+1,n}$, is open in~$D_\ell$, and hence in the ambient space. Induction on~$\ell$ gives the first claim. The second claim follows from the same induction and the chain rule.
\end{proof}

Smoothness is assumed below only where derivatives are used.

A transformer generates text from left to right, so the output of a position must not depend on positions to its right. A mask may also narrow the range of positions on the left, for example to a window of several last positions. Both cases are described by one notion: for each position, a set of input positions is specified on which its output is allowed to depend.

\begin{definition}[Dependence and causality]\label{ltint:p00:causality}
The \emph{dependence} of a step~$F_{\ell,n}$ is a family of sets
\[
 \mathcal J_{\ell,n}(i)\subseteq\{1,\ldots,i\},\qquad i=1,\ldots,n,
\]
where $\mathcal J_{\ell,n}(i)$ is the set of \emph{permitted input positions} for the output of position~$i$. The step $F_{\ell,n}$ is called \emph{causal} with respect to the dependence~$\mathcal J_{\ell,n}$ if for all $\theta\in\Theta_\sigma$, every position $i\in\{1,\ldots,n\}$, and all admissible pairs $(x,\theta),(y,\theta)\in U_{\ell,n}$
\begin{equation}\label{ltint:p00:eq:causal}
 x_j=y_j\ \text{for all } j\in\mathcal J_{\ell,n}(i)
 \quad\Longrightarrow\quad
 F_{\ell,n}(x;\theta)_i=F_{\ell,n}(y;\theta)_i .
\end{equation}
Here $x_j\in E_{\ell,j,n}$ is the component of the state~$x$ at position~$j$, and $F_{\ell,n}(x;\theta)_i\in E_{\ell+1,i,n}$ is the component of the result of the step at position~$i$. If the step also reads separately declared arguments (Definition~\ref{ltint:p00:boundary}), then condition~\eqref{ltint:p00:eq:causal} requires that these arguments also coincide for $x$ and~$y$.

The dependence is called \emph{full prefix} if $\mathcal J_{\ell,n}(i)=\{1,\ldots,i\}$ for all~$i$, and causality with respect to it is called \emph{full prefix causality}.

For a set of positions~$J$, the \emph{projection} of a state~$x$ onto these positions is denoted by $x|_J=(x_j)_{j\in J}$. The set $\{x|_J:(x,\theta)\in U_{\ell,n}\}$ is called the set of \emph{attained values} of the projection at parameters~$\theta$.
\end{definition}

\begin{example}
An attention layer with a causal mask computes the output of position~$i$ from the states of positions $j\le i$, so it is causal with respect to the full prefix dependence. If the mask leaves only a window of the $w$ last positions, then the layer is also causal with respect to the narrower dependence $\mathcal J_{\ell,n}(i)=\{\max(1,i-w+1),\ldots,i\}$.
\end{example}

One instance works at all input lengths with the same parameters. Prefix consistency requires that extending the input on the right does not change what has already been computed: the result on the first $m$ positions of an input of length~$n$ coincides with the result on the input of length~$m$ made up of these positions.

\begin{definition}[Prefix consistency]\label{ltint:p00:prefix}
Let $m\le n$, and let the types of the first $m$ positions be consistent between the lengths $m$ and~$n$: at each boundary~$\ell$, the space of a position $i\le m$ is the same at both lengths, $E_{\ell,i,m}=E_{\ell,i,n}$. The \emph{restriction} to the first $m$ positions is the map
\[
 R_{\ell,m}^{n}:X_{\ell,n}\to X_{\ell,m},\qquad (x_1,\ldots,x_n)\mapsto(x_1,\ldots,x_m).
\]
The family of steps $\{F_{\ell,n}\}$ is called \emph{prefix consistent} if for all such $m\le n$, every step~$\ell$, and every admissible pair $(x,\theta)\in U_{\ell,n}$, the restricted pair $(R_{\ell,m}^{n}x,\theta)$ is admissible at length~$m$, that is, lies in~$U_{\ell,m}$, and
\begin{equation}\label{ltint:p00:eq:prefix}
 R_{\ell+1,m}^{n}F_{\ell,n}(x;\theta)
 =F_{\ell,m}(R_{\ell,m}^{n}x;\theta).
\end{equation}
\end{definition}

Prefix consistency is also used in the mathematical description of stream computations \cite{p00-sprunger2019calculus,p00-sprunger2019delayed}. Here it also includes the compatibility of the domains of definition and one set of parameters at all lengths.

The computation of a transformer is assembled from steps in three ways: steps are executed one after another, the results of two steps are added, as in a residual connection, or the steps are computed side by side, like attention heads. For each way, one needs to know on which input positions the result depends.

\begin{definition}[Connections of steps]\label{ltint:p00:connections}
Let the steps $F_{\ell,n}$ and $F_{\ell+1,n}$ have dependences $\mathcal J_{\ell,n}$ and~$\mathcal J_{\ell+1,n}$. Their \emph{composite dependence} is the dependence
\[
 i\longmapsto\bigcup_{j\in\mathcal J_{\ell+1,n}(i)}\mathcal J_{\ell,n}(j),
\]
that is, the set of input positions on which the output of position~$i$ may depend through some intermediate position~$j$.

Let the steps $F$ and~$G$ be defined on the same domain $U\subseteq X_{\ell,n}\times\Theta_\sigma$ and have dependences $\mathcal J$ and~$\mathcal K$. If the values of $F$ and~$G$ lie in the same space, their \emph{sum} is the step $(x;\theta)\mapsto F(x;\theta)+G(x;\theta)$. The \emph{parallel union} of $F$ and~$G$ is the step $(x;\theta)\mapsto(F(x;\theta),G(x;\theta))$, whose component at position~$i$ is the pair $(F(x;\theta)_i,G(x;\theta)_i)$. The \emph{union of dependences} is the dependence $i\mapsto\mathcal J(i)\cup\mathcal K(i)$.

The \emph{dependence graph} of a chain of steps $F_{0,n},\ldots,F_{L-1,n}$ is the directed graph with vertices $(\ell,i)$, where $0\le\ell\le L$ and $1\le i\le n$, and edges $(\ell,j)\to(\ell+1,i)$ for $j\in\mathcal J_{\ell,n}(i)$. A \emph{permitted path} from an input position~$j$ to an output position~$i$ is a path in this graph from the vertex $(0,j)$ to the vertex $(L,i)$. An input position~$j$ \emph{influences} an output position~$i$ if for some~$\theta$ there are two admissible inputs that differ only at position~$j$ and whose results differ at position~$i$.
\end{definition}

\begin{proposition}[Causal composition]\label{ltint:p00:f02}
\begin{enumerate}
 \item A step $F_{\ell,n}$ is causal with respect to the dependence~$\mathcal J_{\ell,n}$ if and only if for all $\theta$ and~$i$ there exists a map~$\varphi_{i,\theta}$, defined on the set of attained values of the projection $x\mapsto x|_{\mathcal J_{\ell,n}(i)}$, such that $F_{\ell,n}(x;\theta)_i=\varphi_{i,\theta}\bigl(x|_{\mathcal J_{\ell,n}(i)}\bigr)$.
 \item A prefix consistent family of steps is causal with respect to the full prefix dependence. The converse is false.
 \item The composition $F_{\ell+1,n}\circ F_{\ell,n}$ of steps that are causal with respect to the dependences $\mathcal J_{\ell,n}$ and $\mathcal J_{\ell+1,n}$ is causal with respect to their composite dependence.
 \item The sum and the parallel union of steps that are causal with respect to the dependences $\mathcal J$ and~$\mathcal K$ are causal with respect to the union of these dependences.
 \item In particular, the composition, the sum, and the parallel union preserve full prefix causality.
 \item For consistent types and domains of definition, the composition, the sum, and the parallel union preserve prefix consistency.
 \item If the dependence graph has no permitted path from an input position~$j$ to an output position~$i$, then the position~$j$ does not influence the position~$i$. The presence of a permitted path does not by itself prove influence.
\end{enumerate}
\end{proposition}
\begin{proof}
\textit{Item~1.} Let the step be causal. For an attained value~$z$, put $\varphi_{i,\theta}(z)=F_{\ell,n}(x;\theta)_i$, where $x$ is any state with $(x,\theta)\in U_{\ell,n}$ and $x|_{\mathcal J_{\ell,n}(i)}=z$. By condition~\eqref{ltint:p00:eq:causal}, this value does not depend on the choice of~$x$. Conversely, if such a factorization exists, then the coincidence of $x$ and~$y$ on $\mathcal J_{\ell,n}(i)$ implies the coincidence of their results at position~$i$. If the parameters vary, they are included in the argument of the projection, which gives a joint factorization on the attained domain.

\textit{Item~2.} Put $m=i$ in~\eqref{ltint:p00:eq:prefix}. Then the component of $F_{\ell,n}(x;\theta)$ at position~$i$ is equal to the component of $F_{\ell,i}(R_{\ell,i}^{n}x;\theta)$ at the same position and therefore depends only on $x_1,\ldots,x_i$. The converse is refuted by the family $F_n(x)_i=nx_i$ with real components. At each length it is causal with respect to the full prefix dependence. However, for $m<n$ the restriction of its result is equal to $(nx_1,\ldots,nx_m)$, while the result on the restricted input is equal to $(mx_1,\ldots,mx_m)$, and these differ if at least one of the components $x_1,\ldots,x_m$ is nonzero.

\textit{Item~3.} The result of the second step at position~$i$ depends only on the results of the first step at positions $j\in\mathcal J_{\ell+1,n}(i)$, and each of them depends only on the input at positions $\mathcal J_{\ell,n}(j)$. Substituting the factorizations of Item~1 gives the composite dependence.

\textit{Item~4.} The component of the sum and of the parallel union at position~$i$ is expressed through $F(x;\theta)_i$ and $G(x;\theta)_i$, which depend on the positions $\mathcal J(i)$ and $\mathcal K(i)$, respectively.

\textit{Item~5.} If $\mathcal J(i)=\mathcal K(i)=\{1,\ldots,i\}$ for all~$i$, then both the composite dependence and the union of dependences are again equal to $\{1,\ldots,i\}$, since $\bigcup_{j\le i}\{1,\ldots,j\}=\{1,\ldots,i\}$.

\textit{Item~6.} The equalities~\eqref{ltint:p00:eq:prefix} for the individual steps are substituted successively into one another. For the sum and the parallel union it suffices that the restriction acts componentwise.

\textit{Item~7.} We argue by induction on the boundary number. The result at position~$i$ of boundary $\ell+1$ depends only on those positions of boundary~$\ell$ from which an edge of the dependence graph leads to the vertex $(\ell+1,i)$. Therefore the result at boundary~$L$ depends only on those input positions from which a permitted path leads to it. The zero operator is causal with respect to any dependence and depends on nothing, so a permitted path does not guarantee influence.
\end{proof}

\subsection{Components of the Computation}
\label{ltint:p00:mechanisms}

This section specifies the components from which a profile assembles the computation steps: positional rules, attention, merging of heads, local operators, normalizations, and schemes of shared parameters. A general profile admits different variants of each component, so we first specify their interfaces and then one concrete block. Definition~\ref{ltint:p00:f03} introduces the positional interface of an attention head, and Definition~\ref{ltint:p00:f04} introduces the normalization and aggregation of attention. Lemma~\ref{ltint:p00:attention-props} collects the simplest properties of the aggregate, and Proposition~\ref{ltint:p00:measure} writes the aggregate as an integral over a finite measure. Definition~\ref{ltint:p00:f05} specifies the merging of heads, local operators, and shared parameters, and Definition~\ref{ltint:p00:norms} specifies the normalizations RMSNorm and LayerNorm. The section ends with an example of a dense block and with Proposition~\ref{ltint:p00:bos} on the positional signal that a single head obtains from the start token.

An attention head computes the new value of position~$i$ from the values of the positions that it is allowed to read. For this, position~$i$ receives a query, and each position~$j$ that is read receives a key and a value. The pair of a query and a key gives a score, which shows how much the value of position~$j$ is needed by position~$i$. The position number may enter each of these quantities, and the way in which it enters constitutes the positional rules of the profile (Definition~\ref{ltint:p00:f01}). The following definition fixes these quantities without choosing concrete formulas.

\begin{definition}[Positional interface]\label{ltint:p00:f03}
The \emph{positional interface} of an attention head is specified by the maps
\begin{align*}
 x_i^{(0)}&=E(a_i;\theta)+u_i(\theta) &&\text{--- input},\\
 Q_i&=Q(i,x_i;\theta) &&\text{--- query},\\
 K_j&=K(j,x_j;\theta) &&\text{--- key},\\
 s_{ij}&=\mathcal S_{ij}(Q_i,K_j;\theta) &&\text{--- score},\\
 v_{ij}&=V(i,j,x_j;\theta) &&\text{--- value}
\end{align*}
and by the sets $\mathcal J(i)\subseteq\{1,\ldots,i\}$, $i=1,\ldots,n$. Here
\begin{itemize}
 \item $a_i$ is the token at position~$i$, and $x_i$ is the state of this position;
 \item $E$ is the token embedding, that is, the map assigning a vector to a token;
 \item $u_i$ is the absolute positional feature of position~$i$, possibly zero;
 \item $x_i^{(0)}$ is the initial state of position~$i$;
 \item $Q_i$ is the query of position~$i$, and $K_j$ is the key of position~$j$; queries and keys lie in the spaces declared by the profile;
 \item $s_{ij}\in\mathbb R$ is the score of position~$j$ for position~$i$;
 \item $v_{ij}$ is the value that position~$j$ passes to position~$i$; all values of a head belong to one space, which is called the \emph{aggregation space};
 \item $\mathcal J(i)$ is the set of \emph{permitted positions of the head} for position~$i$, that is, the positions whose keys and values the head reads when computing the output of position~$i$; this set is nonempty for each~$i$. The query reads the state of position~$i$ itself, so the dependence of the head is $i\mapsto\mathcal J(i)\cup\{i\}$.
\end{itemize}
If a value does not depend on~$i$, we write $v_j$. The sets $\mathcal J(i)$ specify the mask of the head. The mask is called \emph{full causal} if $\mathcal J(i)=\{1,\ldots,i\}$ for all~$i$; it corresponds to the full prefix dependence of Definition~\ref{ltint:p00:causality}. The positional dependences of normalizations, output projections, local updates, and readout also belong to the profile.
\end{definition}

\begin{remark}
Absolute and relative positional features and positional rotations are particular realizations of the positional interface \cite{b7-attention,p00-shaw2018relative,p00-su2024roformer,p00-press2022alibi}. Let $R_i$ be orthogonal rotations such that $R_i^{\mathsf T}R_j=R_{j-i}$; the notation $R_i$ refers only to this remark. Then
\[
 (R_iQ_i)^{\mathsf T}R_jK_j=Q_i^{\mathsf T}R_{j-i}K_j,
\]
that is, the rotations enter the score only through the matrix $R_{j-i}$, which depends on the relative position. This does not prove that all positions are distinguishable. Prefix consistency of such a profile is verified by means of equality~\eqref{ltint:p00:eq:prefix}.
\end{remark}

The scores of position~$i$ are converted into weights: nonnegative numbers with sum one. The output of the head is the weighted average of the values with these weights. A map that converts scores into weights is called a normalizer. Softmax is the best-known normalizer, but other ones are used below as well, so the following definition specifies a normalizer of general form.

\begin{definition}[Normalization and aggregation of attention]\label{ltint:p00:f04}
Let $J=\mathcal J(i)$ be a nonempty finite set of permitted positions of the head for position~$i$. A \emph{normalizer} is a map
\[
 \mathcal N_J:\mathbb R^J\longrightarrow\Delta_J,
 \qquad \Delta_J=\{a:a_j\ge0,\ \sum_{j\in J}a_j=1\},
\]
where $\Delta_J$ is the set of weights on~$J$, that is, the simplex. The family $(s_{ij})_{j\in J}$ is called the \emph{score row} of position~$i$. The \emph{weights} and the \emph{aggregate} of the head at position~$i$ are given by the formulas
\begin{align*}
 a&=\mathcal N_J((s_{ij})_{j\in J}) &&\text{--- the weight row},\\
 Z_i&=\sum_{j\in J}a_jv_{ij} &&\text{--- the aggregate}.
\end{align*}
A normalizer is called \emph{symmetric} if it is equivariant with respect to permutations of the candidates, that is, of the positions of the set~$J$: a permutation of the scores permutes the weights in the same way. Symmetry is an additional condition, not a part of the definition of a normalizer.

A normalizer belongs to the \emph{positive branch} if the weights are given by positive \emph{potentials}:
\begin{align*}
 w_j&>0 &&\text{--- the potential of position $j$},\\
 W&=\sum_{j\in J}w_j &&\text{--- the sum of the potentials},\\
 a_j&=w_j/W &&\text{--- the weight of position $j$}.
\end{align*}
\emph{Softmax} is obtained for $w_j=\exp(s_{ij})$. A normalizer of general form admits zero weights, and their logarithms are not introduced.
\end{definition}

\begin{example}
Let position~$i=2$ read the positions $J=\{1,2\}$ with scores $s_{21}=0$ and $s_{22}=\ln3$. Softmax gives the potentials $w_1=1$, $w_2=3$ and the weights $a_1=1/4$, $a_2=3/4$, so the aggregate is $Z_2=\tfrac14v_{21}+\tfrac34v_{22}$. The hardmax normalizer, which gives the entire weight to the position with the largest score and, for equal scores, chooses a position by a given rule, also satisfies the definition but does not belong to the positive branch: it gives the weights $a_1=0$, $a_2=1$.
\end{example}

The following lemma collects the properties of the aggregate that are used below.

\begin{lemma}[Properties of the aggregate]\label{ltint:p00:attention-props}
Let the conditions of Definition~\ref{ltint:p00:f04} hold.
\begin{enumerate}
 \item If the normalizer is symmetric, then a constant score row gives equal weights $1/|J|$.
 \item The aggregate $Z_i$ lies in the convex hull of the values $v_{ij}$, $j\in J$.
 \item In the positive branch, with $C^1$ potentials and $C^1$ values, the aggregate is of class~$C^1$.
 \item If the weights and the values of position~$i$ depend only on the states of the positions of some set, then the aggregate $Z_i$ depends only on them. In other words, causality of the aggregate follows from causality of its arguments.
\end{enumerate}
\end{lemma}
\begin{proof}
\textit{Item~1.} Permutations of positions preserve a constant score row. By symmetry, they also preserve the weight row, so all weights are equal. Since their sum is one, each weight equals $1/|J|$.

\textit{Item~2.} The weights are nonnegative and sum to one, so the aggregate is a convex combination of the values.

\textit{Item~3.} The sum of the potentials $W$ is positive, so the weights $a_j=w_j/W$ are of class~$C^1$. The aggregate is a finite sum of products of $C^1$ functions.

\textit{Item~4.} The aggregate is expressed through the weights and the values, so it depends only on those arguments on which they depend.
\end{proof}

The attention aggregate can be written as an integral over a finite measure; this is how attention is described in terms of measures and kernels \cite{p00-tsai2019dissection,p06-vuckovic2020}. If the measure is built only on the features of positions, two positions with equal features merge into one atom. For the measure to retain the position from which each value came, its atoms are labeled with position numbers.

\begin{proposition}[Measure representation]\label{ltint:p00:measure}
Let $J$ be a nonempty finite set of positions, and for each position $j\in J$ let the following be given:
\begin{itemize}
 \item $p_j=(j,f_j)$, a \emph{labeled atom}, that is, the label of position~$j$ together with its feature~$f_j$;
 \item $m_j>0$, the initial mass of the atom;
 \item $w(p_j)=w_j>0$, the potential of the atom.
\end{itemize}
Put
\[
 \mu=\sum_{j\in J}m_j\delta_{p_j},\qquad
 d\nu=\frac{w\,d\mu}{\int w\,d\mu},
\]
where $\delta_p$ is the Dirac measure at the point~$p$, $\mu$ is the initial measure, and $\nu$ is the measure reweighted by the potential~$w$. Then
\begin{enumerate}
 \item the mass of each atom after reweighting is
 \[
  \nu(\{p_j\})=\frac{m_jw_j}{\sum_km_kw_k};
 \]
 \item for a function~$v$ defined on the atoms,
 \[
  \int v\,d\nu=\sum_j\nu(\{p_j\})v(p_j);
 \]
 \item for $m_j=1/|J|$ and $v(p_j)=v_{ij}$, the integral $\int v\,d\nu$ equals the aggregate of the positive branch of attention.
\end{enumerate}
\end{proposition}
\begin{proof}
The integral over a finite atomic measure is the sum of the values at the atoms multiplied by the masses of the atoms. Applying this rule to the function~$w$ and to the indicator of the atom~$p_j$ gives Item~1, and applying it to the function~$v$ gives Item~2. For $m_j=1/|J|$, the factor $1/|J|$ cancels, and the mass of the atom equals the weight $a_j=w_j/W$ of the positive branch; substitution into Item~2 gives Item~3.
\end{proof}

Two atoms with equal features remain distinct because they have different position labels. Positions excluded by the mask do not enter the measure. For arbitrary probability weights, not necessarily of the positive branch, the measure $\sum_j a_j\delta_{p_j}$ is used directly.

A transformer step is composed of several heads, local operators, and a residual connection. The following definition specifies how the outputs of heads are merged, which other operators the profile admits, and how the profile describes parameters shared among several heads.

\begin{definition}[Composition of the components of the computation and shared parameters]\label{ltint:p00:f05}\leavevmode
\begin{enumerate}
 \item \emph{Merging of heads.} The results of the heads $Z_{ih}$ at position~$i$ are merged into the direct product $Z_i^\oplus=(Z_{ih})_h$. The output is determined by the actual \emph{merging operator} specified by the profile. For an affine \emph{output projection} it equals
 \[
  Y_i=OZ_i^\oplus+b .
 \]
 \item \emph{Local operators.} An operator is called \emph{local} if it acts at each position separately, on the declared arguments of this position. State normalization, fully connected nonlinearities, multi-argument operators, gating, and routing are admitted if they belong to the profile. Residual addition acts on compatible vectors, that is, on vectors of one space.
 \item \emph{Shared parameters.} Each independent parameter is stored once. The maps $g_Q,g_K,g_V$ assign to a head number the number of a group of parameters of queries, keys, and values, respectively; they determine the uses of shared parameters.
\end{enumerate}
Here
\begin{itemize}
 \item $h$ is the head number, and $Z_{ih}$ is the aggregate of head~$h$ at position~$i$ (Definition~\ref{ltint:p00:f04});
 \item $O$ is the matrix of the output projection, and $b$ is its bias;
 \item heads with the same group number use the same parameters of this group.
\end{itemize}
\end{definition}

\begin{example}
Ordinary multi-head attention, GQA, and MQA are particular schemes of shared parameters \cite{b7-attention,p00-ainslie2023gqa,p00-shazeer2019mqa}. In ordinary multi-head attention, the maps $g_Q,g_K,g_V$ are bijective: each head has its own parameters. In MQA, the maps $g_K$ and $g_V$ are constant: all heads use the same keys and values. In GQA, the heads are divided into groups, and $g_K$, $g_V$ assign to a head the number of its group.
\end{example}

A normalization divides the state of a position by its root-mean-square magnitude, so that the scale of the state does not change from block to block. Two common normalizations are specified by one map.

\begin{definition}[The normalizations RMSNorm and LayerNorm]\label{ltint:p00:norms}
Let $d$ be the dimension of the state being normalized, and let $\varepsilon\ge0$. Put
\[
 n_\varepsilon(x)=\frac{x}{\sqrt{\|x\|_2^2/d+\varepsilon}},
 \qquad P_d=I-\frac{\mathbf1\mathbf1^{\mathsf T}}d.
\]
Here
\begin{itemize}
 \item $n_\varepsilon$ is the normalizing map; for $\varepsilon>0$ it is defined on all of $\mathbb R^d$, and for $\varepsilon=0$ only for $x\ne0$;
 \item $\mathbf1\in\mathbb R^d$ is the vector of ones;
 \item $P_d$ is the orthogonal projection onto the vectors with zero mean of the coordinates, that is, centering.
\end{itemize}
\emph{RMSNorm} uses $n_\varepsilon(x)$, and \emph{LayerNorm} uses $n_\varepsilon(P_dx)$, both with declared trainable scales and biases \cite{b7-rms,p00-ba2016layernorm}.
\end{definition}

The listed components are assembled into a block. The following example shows a block of a dense profile in which all components are chosen as in common decoder transformers.

\begin{example}[Dense block]\label{ltint:p00:dense-block}
A dense profile with normalization before attention and before the fully connected part specifies the block
\begin{align*}
 t_i&=N_1(x_i) &&\text{--- normalization before attention},\\
 Q_{ih}&=W^Q_{g_Q(h)}t_i+b^Q_{g_Q(h)} &&\text{--- query of head $h$},\\
 K_{jh}&=W^K_{g_K(h)}t_j+b^K_{g_K(h)} &&\text{--- key of head $h$},\\
 v_{jh}&=W^V_{g_V(h)}t_j+b^V_{g_V(h)} &&\text{--- value of head $h$},\\
 s_{ijh}&=\langle A_{ih}Q_{ih},B_{jh}K_{jh}\rangle/\sqrt{d_h}+b^{\rm pos}_{ijh} &&\text{--- score},\\
 y_i&=x_i+O(Z_{ih})_h+b &&\text{--- residual addition after attention},\\
 x'_i&=y_i+G(N_2(y_i)) &&\text{--- residual addition after the fully connected part}.
\end{align*}
Here
\begin{itemize}
 \item $N_1,N_2$ are the normalizations of the profile, for example RMSNorm or LayerNorm (Definition~\ref{ltint:p00:norms});
 \item $W^Q_p,W^K_p,W^V_p$ and $b^Q_p,b^K_p,b^V_p$ are the matrices and biases of group~$p$;
 \item $A_{ih}$ and $B_{jh}$ are the positional maps of the query and of the key;
 \item $d_h$ is the dimension of queries and keys after the consistent positional maps;
 \item $b^{\rm pos}_{ijh}$ is the positional correction to the score;
 \item $Z_{ih}$ is the aggregate of head~$h$ defined in~\ref{ltint:p00:f04};
 \item $G$ is the \emph{fully connected part of the block}, that is, the fully connected transformation.
\end{itemize}
The matrices, biases, and maps belong to one profile. In the SwiGLU variant, the fully connected part combines the product of a linear branch and a branch with the function
\[
 \operatorname{SiLU}(t)=t/(1+\exp(-t))
\]
\cite{p00-shazeer2020glu}.
\end{example}

Normalization after the residual addition specifies a different composition \cite{p00-xiong2020layernorm}. A residual connection does not mean that the block is invertible. Admissibility and smoothness of each map are verified on its actual domain of definition.

A profile may contain no absolute positional features. Nevertheless, a single head can compute the position number if a distinguishable start token stands at the first position. With equal weights, the head averages the indicator of this token over the positions $1,\ldots,i$ and obtains $1/i$. The following proposition states this precisely.

\begin{proposition}[Positional signal of the start token]\label{ltint:p00:bos}
Let the following conditions hold:
\begin{itemize}
 \item the family of profiles admits a choice of token embeddings, reading the indicator of a unique start token BOS, and writing into a free coordinate;
 \item the mask of the head is full causal;
 \item equal scores are attainable;
 \item the normalizer is symmetric.
\end{itemize}
Here the \emph{start token} BOS is a service token that stands at the first position and occurs nowhere else, and a \emph{free coordinate} is a coordinate of the state that equals zero in the token embeddings and is not read by any matrix of the block. Then a single head can write the signal $1/i$ into the free coordinate when positions are numbered from one. In particular, this is realized in a block with RMS normalization with a positive parameter~$\varepsilon$ before attention and with zero output of the fully connected part.
\end{proposition}
\begin{proof}
Choose a separate unit vector for each token and for the free coordinate. On such embeddings, RMS normalization with unit multipliers and a positive parameter has the common factor $(1/d+\varepsilon)^{-1/2}$. The value of the head reads the BOS coordinate and compensates this factor, so it equals one at the first position and zero at the others. Zero queries and keys and zero positional corrections give equal scores, and by Lemma~\ref{ltint:p00:attention-props} the weights are uniform; the average of the values equals $1/i$. The output projection writes it only into the free coordinate. The residual connection and the switched-off fully connected part preserve the record.
\end{proof}

The use of BOS for a positional signal is related to constructions without explicit absolute encoding \cite{p07-kazemnejad2023,p00-yang2024counting}. The head constructed in the proof serves as a witness, that is, an explicit example. It gives the signal at the stated boundary and asserts nothing about an arbitrary subsequent readout.

\subsection{Consistent Transformations and Symmetries}
\label{ltint:p00:symmetry}

This section compares different descriptions of one computation and different computations with one another. The same computation can be written in different internal coordinates and with different parameters, and the agreement of such descriptions must preserve the actual operations, not only individual values. Consistent transformations of coordinates and parameters are considered in works on network symmetries and causal abstraction \cite{p03-armenta2020,p03b-geiger2025}. First we introduce the consistent change of coordinates, its two-sided causal variant, continuous reparameterization, and the transported norm and distance (Definitions~\ref{ltint:p00:f06}, \ref{ltint:p00:src:a02:def:bicausal}, \ref{ltint:p00:src:a02:def:reparam}, and~\ref{ltint:p00:src:a02:def:metric}). Then we define observation and symmetry, orbit and fiber of the observation, and neutral and orbital directions (Definitions~\ref{ltint:p00:f07}, \ref{ltint:p00:src:a08:def:orbit}, and~\ref{ltint:p00:src:a08:def:neutral}); Theorem~\ref{ltint:p00:src:a08:thm:neutral} shows that motion along an orbit does not change the observation. After that we introduce three kinds of agreement of computations (Definition~\ref{ltint:p00:src:a02:def:equivalence}), and Theorem~\ref{ltint:p00:src:a08:thm:compatibility} reduces the agreement of an entire computation to a check of individual nodes of the computation graph. Propositions~\ref{ltint:p00:src:a08:prop:residual}, \ref{ltint:p00:src:a08:prop:rms}, and~\ref{ltint:p00:src:a08:prop:ln} verify the condition of this theorem for residual addition and normalizations, and Lemma~\ref{ltint:p00:attention-symmetry} verifies it for attention. At the end we introduce the trajectory, the causal map between two computations, and the commutativity defect (Definitions~\ref{ltint:p00:trajectory}, \ref{ltint:p00:src:a01:def:bridge}, and~\ref{ltint:p00:src:a01:def:defect}); Theorem~\ref{ltint:p00:src:a01:thm:commute} compares the trajectories of two computations without requiring invertibility.

The internal state at a boundary can be written in another basis, and the computation does not change as a result, provided that each step is recomputed in the new coordinates. The following definition specifies such a recomputation: the state is transferred to the new coordinates by a linear isomorphism, and the step is conjugated by these isomorphisms. In this section the length index~$n$ is omitted where the length is fixed.

\begin{definition}[Consistent change of internal coordinates]
\label{ltint:p00:f06}
Let a linear isomorphism
\[
 C_\ell:X_\ell\longrightarrow X'_\ell.
\]
be given at each boundary~$\ell$. The maps $C_\ell$ are fixed independently of the state and the parameters of the model. A \emph{consistent change of coordinates} specifies a step and its domain of definition by the formulas
\begin{align}
 F'_\ell(x';\theta)
 &=C_{\ell+1}F_\ell(C_\ell^{-1}x';\theta),
 \label{ltint:p00:src:a02:eq:conjugation}\\
 U'_\ell&=\{(C_\ell x,\theta):(x,\theta)\in U_\ell\},
 \label{ltint:p00:src:a02:eq:domain}
\end{align}
where
\begin{itemize}
 \item $X_\ell$ is the space of the complete state at boundary~$\ell$, and $X'_\ell$ is the space of the state in the new coordinates;
 \item $C_\ell$ is the change of coordinates at boundary~$\ell$;
 \item $x'=C_\ell x\in X'_\ell$ is the input state in the new coordinates;
 \item $F'_\ell:U'_\ell\to X'_{\ell+1}$ is the transformed computation step;
 \item $U'_\ell\subseteq X'_\ell\times\Theta_\sigma$ is its domain of admissible pairs.
\end{itemize}
\end{definition}

\begin{example}
Let $C_\ell$ permute the coordinates of the hidden state in the same way at all positions, that is, renumber the neurons. Then the step $F'_\ell$ computes the same thing as $F_\ell$ but receives and produces states with renumbered coordinates.
\end{example}

A change of coordinates that mixes positions may destroy causality: the new coordinate of position~$i$ may depend on positions to its right. Therefore, for causal computations, the change and its inverse are required to be causal, and for a family of lengths the change is required to be consistent with the restriction to the first positions.

\begin{definition}[Two-sided causal change of coordinates]
\label{ltint:p00:src:a02:def:bicausal}
A linear isomorphism $C_{\ell,n}$ is called \emph{two-sided causal} if both it and its inverse are causal with respect to the full prefix dependence (Definition~\ref{ltint:p00:causality}), that is, the mask $j\leq i$, on the corresponding spaces. A family of such isomorphisms is called \emph{prefix consistent} if for $1\leq m\leq n\leq C_\sigma$
\begin{equation}
\label{ltint:p00:src:a02:eq:prefix}
 R'^{\,n}_{\ell,m}C_{\ell,n}=C_{\ell,m}R_{\ell,m}^{n}.
\end{equation}
Here
\begin{itemize}
 \item $C_{\ell,n}:X_{\ell,n}\to X'_{\ell,n}$ is the change of coordinates at boundary~$\ell$ for length~$n$;
 \item $R_{\ell,m}^{n}:X_{\ell,n}\to X_{\ell,m}$ is the original restriction to the first $m$ positions (Definition~\ref{ltint:p00:prefix});
 \item $R'^{\,n}_{\ell,m}:X'_{\ell,n}\to X'_{\ell,m}$ is the restriction in the new coordinates.
\end{itemize}
\end{definition}

The parameters of an instance can also be written in other coordinates. A reparameterization carries the admissible parameters to new ones bijectively and smoothly. Together with the change of coordinates of the state, it transports the entire computation.

\begin{definition}[Continuous reparameterization]
\label{ltint:p00:src:a02:def:reparam}
Let $V\subseteq\Theta_\sigma$ and $V'\subseteq\Theta'_\sigma$ be open admissible domains of parameters. A \emph{continuous reparameterization} is a $C^1$-diffeomorphism $g:V\to V'$, that is, a bijection for which $g$ and $g^{-1}$ are continuously differentiable. For $U_\ell\subseteq X_\ell\times V$, the joint transformation of the state and the parameters is given by the formulas
\begin{align}
 \theta'&=g(\theta),\nonumber\\
 x'&=C_\ell x,\nonumber\\
 F'_\ell(x';\theta')&=
 C_{\ell+1}F_\ell(C_\ell^{-1}x';g^{-1}(\theta')),
 \label{ltint:p00:src:a02:eq:joint}\\
 U'_\ell&=(C_\ell\times g)(U_\ell).\nonumber
\end{align}
Here
\begin{itemize}
 \item $V\subseteq\Theta_\sigma$ is the original admissible domain of parameters;
 \item $V'\subseteq\Theta'_\sigma$ is its image;
 \item $\theta'\in V'$ is the parameter in the new coordinates;
 \item $U'_\ell\subseteq X'_\ell\times V'$ is the transported domain of the step.
\end{itemize}
The same $g$ is applied to all steps and lengths. The maps $C_\ell$ do not depend on~$\theta$.
\end{definition}

If the states are written in new coordinates, it is convenient to measure distances between them in the way they were measured in the old ones. The transported norm and distance do this: they compute the norm or distance of the preimages.

\begin{definition}[Transported norm and distance]
\label{ltint:p00:src:a02:def:metric}
For an isomorphism $C:X\to X'$ and a given norm on $X$, define the \emph{transported norm}
\[
 \|x'\|_{X',C}=\|C^{-1}x'\|_X.
\]
For any metric $d_X$ on $X$, define the \emph{transported distance}
\[
 d_{X',C}(u',v')=d_X(C^{-1}u',C^{-1}v').
\]
Similarly, for a reparameterization $g:V\to V'$, the metric $d_V$ on $V$ is transported to $V'$ by the formula
\[
 d_{V'}(\psi,\varphi)=d_V(g^{-1}(\psi),g^{-1}(\varphi)).
\]
Here
\begin{itemize}
 \item $\|\cdot\|_{X',C}$ is the norm on the new state space;
 \item $d_{X',C}$ is the metric on this space;
 \item $d_{V'}$ is the metric on the new domain of parameters;
 \item $u',v'\in X'$ are the states being compared;
 \item $\psi,\varphi\in V'$ are the parameters being compared.
\end{itemize}
\end{definition}

An observation is what can be learned about an instance from its outputs, for example the output distribution on each input from a declared set. A parameter symmetry is a transformation of the parameters that does not change the observation. Symmetries form a group, and its action on the parameters describes which sets of parameters are indistinguishable by the observation.

\begin{definition}[Observation and symmetry]
\label{ltint:p00:f07}
An \emph{observation} is specified by a family
\[
 F(\theta)=(f_x(\theta))_{x\in\mathcal X},
\]
where
\begin{itemize}
 \item $\Theta$ is the set of admissible parameters of a fixed profile, $\theta\in\Theta$;
 \item $\mathcal X$ is the declared domain of inputs;
 \item $f_x$ is a map from the set $\Theta$ to the space $Y_x$, fixed for the input~$x$.
\end{itemize}
A \emph{symmetry} with respect to $F$ is an admissible bijection $g:\Theta\to\Theta$ such that
\[
 F(g\theta)=F(\theta)\qquad(\theta\in\Theta).
\]
Admissibility means preservation of the profile, the types, the shared parameters, the fixed components, and the domain of comparison. If the domain changes, the spaces must first be made consistent by changes of coordinates and reparameterization (Definitions~\ref{ltint:p00:f06} and~\ref{ltint:p00:src:a02:def:reparam}).

A \emph{group action} of a group~$G$ with identity~$e$ on~$\Theta$ is an assignment to each $g\in G$ of a bijection $\theta\mapsto g\theta$ such that $e\theta=\theta$ and $(gh)\theta=g(h\theta)$. The action \emph{preserves} the observation~$F$ if each $g\in G$ acts as a symmetry with respect to~$F$.
\end{definition}

\begin{example}
Let $\theta=(A,B)$, where $A$ is a $k\times m$ matrix and $B$ is a $p\times k$ matrix, and let the observation on an input $x\in\mathbb R^m$ be $f_x(\theta)=BAx$. The group $\operatorname{GL}(k)$ of invertible matrices acts on the parameters by the rule $M(A,B)=(MA,BM^{-1})$, and this action preserves the observation, since $BM^{-1}MAx=BAx$.
\end{example}

The set of parameters into which a given parameter is carried by the group action is called its orbit. All parameters of the orbit are indistinguishable by the observation, but there may be more indistinguishable parameters; their set is called the fiber of the observation.

\begin{definition}[Orbit, stabilizer, and fiber of the observation]
\label{ltint:p00:src:a08:def:orbit}
For an action of $G$ and a parameter $\theta$ define
\begin{align*}
 \mathcal O_\theta&=\{g\theta:g\in G\},\\
 G_\theta&=\{g\in G:g\theta=\theta\},\\
 \mathcal F_\theta&=\{\eta\in\Theta:F(\eta)=F(\theta)\}.
\end{align*}
Here
\begin{itemize}
 \item $\mathcal O_\theta$ is the \emph{orbit} of the parameter;
 \item $G_\theta$ is the \emph{stabilizer} of the parameter;
 \item $\mathcal F_\theta$ is the \emph{fiber of the observation}.
\end{itemize}
\end{definition}

\begin{example}
In the preceding example take $\theta=(0,0)$. Its orbit consists of one point, the stabilizer is the whole group $\operatorname{GL}(k)$, and the fiber of the observation consists of all pairs $(A,B)$ with $BA=0$. It contains pairs outside the orbit, for example $(A,0)$ with $A\ne0$.
\end{example}

If the observation is differentiable, one can ask in which directions a small change of the parameters does not change the observation to first order. Such directions are called neutral. The directions along which the parameter moves along the orbit of the group are called orbital.

\begin{definition}[Neutral and orbital directions]
\label{ltint:p00:src:a08:def:neutral}
Let $\Theta$ be open in $\mathbb R^m$, let the spaces $Y_x$ be real and finite-dimensional, and let each $f_x$ be continuously differentiable. The \emph{space of neutral directions} at the point~$\theta$ is given by the equality
\[
 K_\theta=\bigcap_{x\in\mathcal X}\ker Df_x(\theta).
\]
For a finite-dimensional Lie group $G$ with a $C^1$ action, the \emph{space of orbital directions} is
\[
 L_\theta=\operatorname{im}D_e(g\mapsto g\theta),
\]
where $D_e$ is the derivative at the identity of the group. This is the tangent space of the local orbital branch. Without a smooth group, one can use the linear span of the velocities of declared differentiable curves of the orbit, without assuming a manifold structure of the whole orbit.
\end{definition}

\begin{example}
In the example with the observation $f_x(\theta)=BAx$, differentiation gives $Df_x(\theta)[(\dot A,\dot B)]=(\dot BA+B\dot A)x$. Therefore $K_\theta$ consists of the directions with $\dot BA+B\dot A=0$, and $L_\theta$ consists of the directions $(XA,-BX)$, where $X$ is an arbitrary $k\times k$ matrix. Each orbital direction is neutral: $-BXA+BXA=0$.
\end{example}

The following theorem shows that this inclusion always holds.

\begin{theorem}[Exact and infinitesimal neutrality]
\label{ltint:p00:src:a08:thm:neutral}
Let the conditions of Definition~\ref{ltint:p00:src:a08:def:neutral} hold, and let the group action of $G$ preserve the observation~$F$.
\begin{enumerate}
 \item The space of orbital directions is contained in the space of neutral directions: $L_\theta\subseteq K_\theta$.
 \item Moving along the orbit preserves the observation exactly.
 \item For $v\in K_\theta$ along an admissible line, for each fixed~$x$,
 \[
  f_x(\theta+tv)-f_x(\theta)=o(|t|).
 \]
 \item For a finite set of inputs, the estimate of Item~3 is uniform over it.
\end{enumerate}
\end{theorem}
\begin{proof}
\textit{Item~1.} Let $\gamma$ be a curve in the orbit with $\gamma(0)=\theta$. Differentiating the equality $f_x(\gamma(t))=f_x(\theta)$ gives $Df_x(\theta)\gamma'(0)=0$. This holds for all~$x$, whence the inclusion follows.

\textit{Item~2} follows from the definition of symmetry: $F(g\theta)=F(\theta)$.

\textit{Item~3.} The equality is the definition of differentiability with zero linear term.

\textit{Item~4.} The maximum of a finite number of quantities of order $o(|t|)$ has the same order.
\end{proof}

The orbit of a group of symmetries is contained in the fiber of the observation: this follows from the definition of symmetry. The converse inclusion requires a separate proof, as the example after Definition~\ref{ltint:p00:src:a08:def:orbit} shows. Membership in the kernel of the derivative does not prove the existence of a curve of exact symmetries.

Two computations can be regarded as identical to different degrees. Their internal states may be carried into one another by changes of coordinates; they may differ by a parameter symmetry of one profile; finally, they may coincide only in the observation. The following definition distinguishes these three relations.

\begin{definition}[Three kinds of agreement of computations]
\label{ltint:p00:src:a02:def:equivalence}
We distinguish the following relations.
\begin{itemize}
 \item \emph{Coordinate agreement} is the existence of changes of coordinates and, when parameterized families are compared, of a reparameterization from Definitions~\ref{ltint:p00:f06} and~\ref{ltint:p00:src:a02:def:reparam}, which make the steps, the input map, and the output readout agree on the declared domains. For individual instances, agreement of coordinates and a fixed pair of parameters suffices. \emph{Causal agreement} is a coordinate agreement that also satisfies the conditions of Definition~\ref{ltint:p00:src:a02:def:bicausal}.
 \item A \emph{realizable parameter symmetry} of a fixed profile is an invertible change of its admissible parameters that preserves the explicitly declared observation (Definition~\ref{ltint:p00:f07}) on all admissible inputs. If it induces consistent changes of internal coordinates, we obtain an \emph{architecturally realized coordinate agreement}.
 \item \emph{Functional equivalence} of instances is the equality of their observations on a common declared domain of external inputs, without any claim about the correspondence of internal representations. For families, explicitly matched pairs of parameters are compared.
\end{itemize}
\end{definition}

It is hard to check the agreement of an entire computation at once. The following theorem reduces it to a check of each node of the computation graph: if each operator carries transformed arguments to the transformed result, then all states of the computation are transformed.

\begin{theorem}[Compatible action on a computation]
\label{ltint:p00:src:a08:thm:compatibility}
Let the computation for each admissible length be given by a finite acyclic graph (Definition~\ref{ltint:p00:f01}), and let $g$ be an admissible transformation of the shared parameters. Assume that the following conditions hold:
\begin{enumerate}
 \item for each node $v$ and all admissible arguments
 \begin{equation}\label{ltint:p00:eq:node}
  M_v((C_e x_e)_{e\in\mathrm{in}(v)};(g\theta)_v)
  =C_{\mathrm{out}(v)}M_v((x_e)_{e\in\mathrm{in}(v)};\theta_v);
 \end{equation}
 \item the domains of definition are preserved in both directions;
 \item the maps on positional states are two-sided causal;
 \item when prefix consistency is required, these maps commute with the restrictions to the first positions;
 \item the input states are consistent: on each input edge~$e$, the computation with the parameters $g\theta$ receives the state $x'_e=C_e x_e$, where $x_e$ is the state of the computation with the parameters~$\theta$.
\end{enumerate}
Here
\begin{itemize}
 \item $M_v$ is the operator of the node $v$, and $\theta_v$ are the parameters that it uses;
 \item $x_e$ is the state on the edge $e$, and $C_e$ is an invertible map on the space of this edge;
 \item $\mathrm{in}(v)$ and $\mathrm{out}(v)$ are the inputs and the output of the node; for several outputs, $C_{\mathrm{out}(v)}$ is the product of the corresponding maps.
\end{itemize}
Then
\begin{enumerate}
 \item all states that the computation reaches on admissible inputs are transformed by the rule $x'_e=C_e x_e$;
 \item if the maps on the input and on the observed output boundaries are identities, the observation is preserved;
 \item if the boundary maps are not identities, the corresponding equivariance of the observation is obtained.
\end{enumerate}
\end{theorem}
\begin{proof}
The input states are consistent by condition~5. Traverse the nodes in topological order: substituting equality~\eqref{ltint:p00:eq:node} for the next node gives the required equality on each edge leaving it. Induction along this order reaches the observed boundary, which proves Item~1. Items~2 and~3 are obtained by substituting the boundary maps into Item~1.
\end{proof}

The proof uses conditions~1, 2, and~5, while conditions~3 and~4 ensure the causality and the prefix consistency of the transformed computation. By Proposition~\ref{ltint:p00:f02}, a two-sided causal change preserves full prefix causality, and commuting with the restrictions preserves prefix consistency. If a step is causal with respect to a dependence narrower than the full prefix dependence, this is not enough: a two-sided causal change may mix into a position $j\in\mathcal J_{\ell,n}(i)$ the values of positions outside $\mathcal J_{\ell,n}(i)$. Therefore consistency must be checked precisely for the permitted input positions of the step. Internal agreement or a parameter symmetry does not follow from functional equivalence. The transported norm does not automatically coincide with a previously chosen Euclidean norm in the new coordinates.

Condition~\eqref{ltint:p00:eq:node} is checked separately for each kind of node. For residual addition it holds if one and the same linear map is used on both summands and on the sum.

\begin{proposition}[Residual addition]
\label{ltint:p00:src:a08:prop:residual}
Let a node perform residual addition $R(x,z)=x+z$ on a common space, and let the maps $C_x$, $C_z$, and $C_{\rm out}$ on its inputs and output be linear.
\begin{enumerate}
 \item For $C_x=C_z=C_{\rm out}$, condition~\eqref{ltint:p00:eq:node} holds for this node.
 \item If the arguments $x$ and $z$ are free, that is, run over the whole space, these equalities are necessary.
\end{enumerate}
\end{proposition}
\begin{proof}
\textit{Item~1} follows from linearity. \textit{Item~2} is shown by the substitutions $x=0$ and $z=0$.
\end{proof}

For a normalization node $N_\theta$ with a map $C$ on the input and a map $C'$ on the output, condition~\eqref{ltint:p00:eq:node} takes the form $N_{g\theta}C=C'N_\theta$; this is a general criterion for an arbitrary normalization. Orthogonal symmetries of normalized residual spaces are considered in \cite{p03-ashkboos2024,p00-tran2025equivariant}. The following two propositions find all pairs of maps $C,C'$ at different boundaries for a fixed normalization parameter.

\begin{proposition}[Exact pairs for RMS normalization]
\label{ltint:p00:src:a08:prop:rms}
Let $d\ge1$,
\[
 n_\varepsilon(x)=\frac{x}{\sqrt{\|x\|^2/d+\varepsilon}},
\]
and let $C,C'\in\operatorname{GL}(d)$.
\begin{enumerate}
 \item For fixed $\varepsilon>0$, the equality $n_\varepsilon(Cx)=C'n_\varepsilon(x)$ for all $x$ is equivalent to $C'=C$ and $C$ being orthogonal.
 \item For $\varepsilon=0$ on the domain $x\ne0$, this equality is equivalent to the conditions
 \[
  C=\lambda Q,\qquad C'=Q,\qquad \lambda>0,\quad Q^{\mathsf T}Q=I.
 \]
\end{enumerate}
\end{proposition}
The proof is given in Appendix~\ref{ltint:p00:src:a08:prop:rms:proof}.

\begin{proposition}[Exact pairs for normalization with centering]
\label{ltint:p00:src:a08:prop:ln}
Let $d\ge1$, let $P=I-\mathbf1\mathbf1^{\mathsf T}/d$ be the orthogonal projection onto the space $E=\operatorname{im}P$ of vectors with zero mean, let $L=\ker P$, and let the normalization operator be $n_\varepsilon(Px)$. Let $C,C'\in\operatorname{GL}(d)$.
\begin{enumerate}
 \item For $\varepsilon>0$, the equality
 \[
  n_\varepsilon(PCx)=C'n_\varepsilon(Px)
 \]
 on all of $\mathbb R^d$ is equivalent to $PC=C'P$ and the restriction $C'|_E:E\to E$ being orthogonal.
 \item For $\varepsilon=0$, $d\ge2$, on the domain $Px\ne0$, which the transformation $C$ preserves in both directions, the criterion has the form
 \[
  C(L)=L,\qquad C'(E)=E,\qquad PC|_E=\lambda Q,\qquad C'|_E=Q,
 \]
 where $\lambda>0$ and $Q$ is orthogonal on~$E$.
 \item For $d=1$ and $\varepsilon=0$, this domain is empty.
\end{enumerate}
\end{proposition}
The proof is given in Appendix~\ref{ltint:p00:src:a08:prop:ln:proof}.

Trainable multipliers, biases, and the joint use of parameters require a separate check of the entire mechanism. For attention nodes, condition~\eqref{ltint:p00:eq:node} reduces to the following equalities.

\begin{lemma}[Symmetries of attention]
\label{ltint:p00:attention-symmetry}
Let $a_j=w_j/W$ and $a'_j=w'_j/W'$ be weight rows of the positive branch with potentials $w_j$ and~$w'_j$ (Definition~\ref{ltint:p00:f04}), and let $v_j$ and $v'_j$ be values.
\begin{enumerate}
 \item The equality of the normalized rows $a'=a$ is equivalent to proportionality of the potentials, that is, to a common shift of their logarithms.
 \item Under a joint change of the weights and the values, the equality of the aggregates $\sum_ja'_jv'_j=\sum_ja_jv_j$ is equivalent to
 \[
  \sum_j a'_j(v'_j-v_j)=-\sum_j(a'_j-a_j)v_j.
 \]
 \item If the actual positional arguments of the score are preserved, then a consistent contragredient change of queries and keys $Q'=CQ$, $K'=C^{-\mathsf T}K$ with an invertible matrix~$C$ preserves their scalar product: $Q'^{\mathsf T}K'=Q^{\mathsf T}K$.
\end{enumerate}
\end{lemma}
\begin{proof}
\textit{Item~1} follows from the equality $w'_j/W'=w_j/W$: it means $w'_j=(W'/W)w_j$ for all~$j$.

\textit{Item~2} is obtained by subtracting the two weighted sums.

\textit{Item~3.} We have $(CQ)^{\mathsf T}C^{-\mathsf T}K=Q^{\mathsf T}C^{\mathsf T}C^{-\mathsf T}K=Q^{\mathsf T}K$.
\end{proof}

The non-identifiability of weights from the output of attention is considered in \cite{p03-brunner2020}. None of the conditions of this section establishes the completeness of the symmetries of the whole model.

A change of coordinates is invertible. Often one needs to compare two different computations, for example a model and its simplified description, through a map that need not be invertible. Then, instead of the equality of steps in new coordinates, one checks how much each step violates commutation with this map. For this, we first name the sequence of states through which the computation passes.

\begin{definition}[Trajectory]
\label{ltint:p00:trajectory}
Let the parameters~$\theta$ be fixed, and let $x_0$ be an admissible initial state. The \emph{trajectory} of the computation from~$x_0$ is the sequence of complete states $x_0,x_1,\ldots,x_L$ connected by the transitions $x_{\ell+1}=F_\ell(x_\ell;\theta)$ through the steps (Definition~\ref{ltint:p00:boundary}); all pairs $(x_\ell,\theta)$ must be admissible. The members of the trajectory are called \emph{attained states}. If the parameters are fixed in an argument, their argument is omitted: $x_{\ell+1}=F_\ell(x_\ell)$.
\end{definition}

\begin{definition}[Causal map]
\label{ltint:p00:src:a01:def:bridge}
Let $X_\ell,Y_\ell$ be the state spaces of two computations at consistent positions. We fix an explicitly given \emph{causal map}
\[
 C_\ell^{\rm br}:X_\ell\longrightarrow Y_\ell,
\]
defined on the states being compared. It need not be invertible or norm-preserving.
\end{definition}

\begin{example}
The simplest noninvertible causal map is the projection of the state of each position onto a part of its coordinates, the same at all positions. It assigns to a state of the model a state of the description that tracks only these coordinates.
\end{example}

\begin{definition}[Commutativity defect]
\label{ltint:p00:src:a01:def:defect}
Let $F_\ell:X_\ell\to X_{\ell+1}$ and $G_\ell:Y_\ell\to Y_{\ell+1}$ be two steps for fixed parameters, and let causal maps $C_\ell^{\rm br}$ and $C_{\ell+1}^{\rm br}$ be given at their boundaries. Denote by $\Phi_F,\Phi_G$ the compositions of all steps of the first and of the second computation. The \emph{commutativity defect} is defined on the common admissible domain, that is, on the states~$x$ for which $F_\ell(x)$, $C_\ell^{\rm br}x$, $G_\ell(C_\ell^{\rm br}x)$, and $C_{\ell+1}^{\rm br}F_\ell(x)$ are defined, by the formula
\begin{equation}
\label{ltint:p00:src:a01:eq:defect}
 \delta_\ell(x)=
 G_\ell(C_\ell^{\rm br}x)-C_{\ell+1}^{\rm br}F_\ell(x)
 \in Y_{\ell+1}.
\end{equation}
If the inputs are consistent as $y=C_\ell^{\rm br}x$, the defect equals the difference between the output of the step~$G_\ell$ and the image of the output of the step~$F_\ell$, that is, the local output deviation.
\end{definition}

If the defect is zero at each step, then the causal map carries the trajectory of the first computation into the trajectory of the second. The following theorem asserts this for the entire trajectory and for the outputs.

\begin{theorem}[Commutativity of consistent computations]
\label{ltint:p00:src:a01:thm:commute}
Let the computations being compared be admissible, and let $\delta_\ell(x_\ell)=0$ at all attained states of the trajectory $x_{\ell+1}=F_\ell(x_\ell)$.
\begin{enumerate}
 \item Then
 \[
  C_L^{\rm br}\Phi_F(x_0)=\Phi_G(C_0^{\rm br}x_0).
 \]
 \item Let, in addition, the output maps $H_F,H_G$ have a common codomain, and let $H_F=H_G\circ C_L^{\rm br}$ hold at the attained output. Then for $y_0=C_0^{\rm br}x_0$
 \[
  H_F(\Phi_F(x_0))=H_G(\Phi_G(y_0)).
 \]
\end{enumerate}
\end{theorem}
\begin{proof}
\textit{Item~1.} We argue by induction on the steps. If $y_\ell=C_\ell^{\rm br}x_\ell$, then the zero defect gives $y_{\ell+1}=C_{\ell+1}^{\rm br}x_{\ell+1}$.

\textit{Item~2.} After the last step, we apply the equality of the output maps.
\end{proof}

Thus invertibility of the causal map is not needed for the agreement of a particular trajectory if the local defects vanish. This makes it possible to consider partial representations without identifying them with a change of coordinates.

\subsection{Differential Properties and Transfer of Changes}
\label{ltint:p00:derivatives}

This section studies how a change of the input or of the parameters is transported through the steps of the computation. For a smooth computation, the influence is determined by the composition of the derivatives of the steps. Definition~\ref{ltint:p00:src:a01:def:jacobians} introduces the partial derivatives of a step and their blocks over positions. Theorem~\ref{ltint:p00:src:a01:thm:causal-jacobian} shows that causality annihilates the blocks of forbidden positions, and Theorem~\ref{ltint:p00:f08} and Proposition~\ref{ltint:p00:src:a01:prop:jacobian-paths} express the derivative of a multilayer computation through products of derivatives of steps and sums over paths. For finite changes, instead of linearization at a single point, one needs the mean Jacobian along an admissible path (Definition~\ref{ltint:p00:src:a01:def:transfer}); Theorems~\ref{ltint:p00:f09}, \ref{ltint:p00:src:a01:thm:joint-transfer}, and~\ref{ltint:p00:src:a01:thm:mixed} give exact formulas for the transport of a change and for the interaction of changes. At the end, the same questions are solved for attention: the finite difference of aggregates (Theorem~\ref{ltint:p00:src:a04:thm:delta}), the total differential of attention (Theorem~\ref{ltint:p00:f10}), the output projection (Proposition~\ref{ltint:p00:src:a04:prop:output}), and shared parameters (Theorem~\ref{ltint:p00:src:a04:thm:sharing}).

Throughout this section the input length~$n$ is fixed, and
\[
 \Phi_n(x_0;\theta)=x_L
\]
denotes the composition of all steps from the initial state $x_0$ to the last boundary, that is, the map $F_{L-1,n}\circ\cdots\circ F_{0,n}$ of Lemma~\ref{ltint:p00:composition}.

The derivative of a step with respect to the state shows how a small change of the state changes the result of the step, and the derivative with respect to the parameters shows how a small change of the parameters changes it. The block of the derivative over positions shows how a change at the input position~$j$ affects the output position~$i$.

\begin{definition}[Partial derivatives]
\label{ltint:p00:src:a01:def:jacobians}
Let $F:U\subseteq X\times\Theta_\sigma\to Y$ be a map of class $C^1$ on an open set $U$ in the product of the state space and the space of independent parameters. Put
\begin{align*}
 J(x,\theta)&=D_xF(x;\theta)\in\mathcal L(X,Y) &&\text{--- derivative with respect to the state},\\
 K(x,\theta)&=D_\theta F(x;\theta)\in\mathcal L(\mathbb R^{P_\sigma},Y) &&\text{--- derivative with respect to the parameters}.
\end{align*}
The \emph{block of the derivative} for an output position~$i$ and an input position~$j$ is defined by the formula
\[
 J_{ij}(x,\theta)=\pi_iJ(x,\theta)\iota_j.
\]
Here
\begin{itemize}
 \item $\mathcal L(X,Y)$ is the space of linear maps from $X$ to~$Y$;
 \item $\pi_i$ is the projection of the complete state onto the output position~$i$;
 \item $\iota_j$ is the embedding of the space of the input position~$j$ into the complete state.
\end{itemize}
The matrix of the derivative~$J$ is also called the \emph{Jacobian}.
\end{definition}

Causality forbids the output of position~$i$ to depend on positions outside $\mathcal J(i)$. Therefore a change at such a position does not change the output, and the corresponding block of the derivative is zero.

\begin{theorem}[Causality of the derivative]
\label{ltint:p00:src:a01:thm:causal-jacobian}
Let $F$ be causal with respect to the dependence~$\mathcal J$ on an open set~$U$.
\begin{enumerate}
 \item On the whole domain~$U$, the blocks of forbidden positions are zero:
 \begin{equation}
 \label{ltint:p00:src:a01:eq:forbidden-zero}
  J_{ij}(x,\theta)=0\qquad(j\notin\mathcal J(i)).
 \end{equation}
 \item For a full causal mask, that is, for the full prefix dependence, the derivative $J$ is block lower triangular.
 \item Let $P_i$ be the projection onto the permitted input coordinates and parameters, and let $f_i$ be the joint factorization of the output of position~$i$ from Proposition~\ref{ltint:p00:f02}, that is, $\pi_iF=f_i\circ P_i$ on~$U$. Then the factors $f_i$ are of class $C^1$ on the open sets $P_i(U)$, and
 \[
  D(\pi_i F)=Df_i(P_i(x,\theta))\,DP_i.
 \]
 \item The converse inference from~\eqref{ltint:p00:src:a01:eq:forbidden-zero} to causality holds if, for each $i$, the nonempty sections of $U$ at fixed permitted coordinates and parameters are connected.
\end{enumerate}
\end{theorem}
The proof is given in Appendix~\ref{ltint:p00:src:a01:thm:causal-jacobian:proof}.

The derivative of a multilayer computation is composed of the derivatives of the steps. A change introduced at step~$\ell$ is transported further by the derivatives with respect to the state of all subsequent steps.

\begin{theorem}[Derivative of a multilayer computation]
\label{ltint:p00:f08}
Let $x_{\ell+1}=F_\ell(x_\ell;\theta)$ be a trajectory (Definition~\ref{ltint:p00:trajectory}) of $C^1$ steps on open domains, and let
\[
 J_\ell=D_xF_\ell(x_\ell;\theta),\qquad
 K_\ell=D_\theta F_\ell(x_\ell;\theta).
\]
For boundaries $a\le b$, denote by $J_{b:a}$ the composition of the derivatives from boundary $a$ to boundary~$b$:
\[
 J_{b:a}=J_{b-1}\cdots J_a,\qquad J_{a:a}=\mathrm{id}.
\]
\begin{enumerate}
 \item For a variation of the input $v_0$ and a common variation of the parameters $\eta$, the derivative of the trajectory satisfies the recursion
 \begin{equation}
 \label{ltint:p00:src:a01:eq:variation}
  v_{\ell+1}=J_\ell v_\ell+K_\ell\eta,
 \end{equation}
 where $v_\ell$ is the variation of the state at boundary~$\ell$.
 \item For an input independent of the parameters,
 \begin{align}
  D_x\Phi_n&=J_{L:0},\label{ltint:p00:src:a01:eq:stack-x}\\
  D_\theta\Phi_n&=\sum_{\ell=0}^{L-1}J_{L:\ell+1}K_\ell .
  \label{ltint:p00:src:a01:eq:stack-theta}
 \end{align}
 \item If the input depends on the parameters, $x_0=x_0(\theta)$, then the term $J_{L:0}D_\theta x_0$ is added to~\eqref{ltint:p00:src:a01:eq:stack-theta}.
\end{enumerate}
\end{theorem}
\begin{proof}
The derivative of the extended step $(x,\theta)\mapsto(F_\ell(x;\theta),\theta)$ has the block form
\[
 \begin{pmatrix}J_\ell&K_\ell\\0&\mathrm{id}_{\Theta_\sigma}\end{pmatrix}.
\]
The chain rule gives~\eqref{ltint:p00:src:a01:eq:variation}, that is, Item~1. Successive substitution of this recursion gives~\eqref{ltint:p00:src:a01:eq:stack-x} and~\eqref{ltint:p00:src:a01:eq:stack-theta}, including the case $L=0$. The same substitution with the initial variation $v_0=D_\theta x_0\,\eta$ gives Item~3.
\end{proof}

The product of the derivatives of steps can be expanded over positions: a block of the product is the sum of the contributions of all paths through intermediate positions. Under causality, only the paths along permitted dependences remain.

\begin{proposition}[Decomposition of blocks over paths]
\label{ltint:p00:src:a01:prop:jacobian-paths}
\begin{enumerate}
 \item The block $(i,j)$ of the product $J_{b:a}$ equals the sum
 \begin{equation}
 \label{ltint:p00:src:a01:eq:jacobian-paths}
  (J_{b:a})_{ij}
  =\sum_{i_a=j,\,i_b=i}
  (J_{b-1})_{i_b i_{b-1}}\cdots(J_a)_{i_{a+1}i_a},
 \end{equation}
 where the summation runs over the intermediate positions $i_{a+1},\ldots,i_{b-1}$.
 \item If the steps are causal, it suffices to take in the sum the paths along permitted dependences, that is, the paths in the dependence graph (Definition~\ref{ltint:p00:connections}) from boundary~$a$ to boundary~$b$.
 \item If there are no such paths from position~$j$ to position~$i$, the block $(J_{b:a})_{ij}$ is zero. For $a=b$ the identity operator acts.
\end{enumerate}
\end{proposition}
The proof is given in Appendix~\ref{ltint:p00:src:a01:prop:jacobian-paths:proof}.

Products of Jacobians in the propagation of derivatives are well known, in particular in the analysis of recurrent computations \cite{p00-pascanu2013difficulty}. Here they act at complete live boundaries with one set of independent parameters.

The derivative at a single point describes only small changes. For a finite change of the state from $x$ to $y$, the derivative is averaged over the segment between them. Such an average is called the mean Jacobian; Theorem~\ref{ltint:p00:f09} shows that it transports the change exactly.

\begin{definition}[Mean Jacobian]
\label{ltint:p00:src:a01:def:transfer}
Let $F$ be of class $C^1$ on an open domain containing the segment between admissible states $x,y$ at a fixed~$\theta$. Put $h=y-x$ and define the \emph{mean Jacobian}
\begin{equation}
\label{ltint:p00:src:a01:eq:transfer}
 B_x(x,y;\theta)=\int_0^1 D_xF(x+th;\theta)\,dt
 \in\mathcal L(X,Y).
\end{equation}
The integral is taken in the finite-dimensional space of linear maps, and not only for an individual vector~$h$.
\end{definition}

\begin{theorem}[Exact transport and preservation of causality]
\label{ltint:p00:f09}
Let the conditions of Definition~\ref{ltint:p00:src:a01:def:transfer} hold.
\begin{enumerate}
 \item The mean Jacobian transports the change exactly:
 \begin{equation}
 \label{ltint:p00:src:a01:eq:exact-transfer}
  F(y;\theta)-F(x;\theta)=B_x(x,y;\theta)h.
 \end{equation}
 \item If $F$ is causal with respect to one and the same dependence in an open neighborhood of the whole segment, then the forbidden blocks of $B_x$ are zero, and
 \[
  (B_x)_{ij}=\int_0^1 J_{ij}(x+th,\theta)\,dt.
 \]
 \item If $\|D_xF(x+th;\theta)\|\leq M$ for all $t\in[0,1]$, then
 \begin{align*}
  \|B_x\|&\leq M,\\
  \|F(y;\theta)-F(x;\theta)\|&\leq M\|h\|.
 \end{align*}
 \item For $x=y$ the operator $B_x$ equals $D_xF(x;\theta)$.
\end{enumerate}
\end{theorem}
\begin{proof}
\textit{Item~1.} For $g(t)=F(x+th;\theta)$ the chain rule gives $g'(t)=D_xF(x+th;\theta)h$. By continuity of the derivative and the fundamental theorem of calculus,
\[
 g(1)-g(0)=\int_0^1 D_xF(x+th;\theta)h\,dt.
\]
Evaluating a linear map on a fixed $h$ is a continuous linear operation, so it commutes with integration.

\textit{Item~2.} Extracting a block is also a continuous linear operation and commutes with integration, which gives the formula for the blocks. The zeros of the blocks follow from Theorem~\ref{ltint:p00:src:a01:thm:causal-jacobian}.

\textit{Item~3} follows from the inequality for the norm of an integral, and \textit{Item~4} follows from integrating a constant derivative.
\end{proof}

If both the state and the parameters change, the same technique is applied to a segment in the product of the state space and the parameter space.

\begin{theorem}[Joint deviation of the state and the parameters]
\label{ltint:p00:src:a01:thm:joint-transfer}
Let $z(t)=(x+th,\theta+t\eta)$, where $h=y-x$ and $\eta=\vartheta-\theta$, and let the whole joint segment $z([0,1])$ lie in the open domain of the $C^1$ map~$F$. Define
\begin{align*}
 B_x&=\int_0^1 D_xF(z(t))\,dt,\\
 B_\theta&=\int_0^1 D_\theta F(z(t))\,dt.
\end{align*}
\begin{enumerate}
 \item The joint change decomposes exactly:
 \begin{equation}
 \label{ltint:p00:src:a01:eq:joint-transfer}
  F(y;\vartheta)-F(x;\theta)=B_xh+B_\theta\eta.
 \end{equation}
 \item Under a constant dependence and causality on an open domain, the operator $B_x$ preserves the permitted block structure. For $B_\theta$ no such conclusion holds in general.
 \item If the norms of the partial derivatives on the segment are bounded by the numbers $M_x,M_\theta$, then
 \[
  \|F(y;\vartheta)-F(x;\theta)\|
  \leq M_x\|h\|+M_\theta\|\eta\|.
 \]
\end{enumerate}
\end{theorem}
\begin{proof}
We apply Theorem~\ref{ltint:p00:f09} to the map on the product $X\times\Theta_\sigma$ and decompose the total derivative over the two coordinates. Linearity of the integral gives Item~1, and the triangle inequality gives Item~3. The zero blocks in Item~2 follow from~\eqref{ltint:p00:src:a01:eq:forbidden-zero}.
\end{proof}

\begin{remark}
Integration of derivatives along a path is also used in attribution methods \cite{p00-sundararajan2017axiomatic}. Let the total derivative be Lipschitz with constant~$H$ on the segment, and let $\Delta$ be the total change of the argument. Then the remainder after the linear term is bounded by $H\|\Delta\|^2/2$: it is obtained by integrating the bound $Ht\|\Delta\|^2$. Without such a condition, a quadratic remainder is not guaranteed. An inadmissible segment cannot be used: one needs an admissible piecewise smooth path with an integral along the tangent, or a \emph{finite comparison}, that is, a comparison of the values themselves at two points without derivatives.
\end{remark}

A joint change of the state and the parameters may give more or less than the sum of the separate changes. The difference is measured by the mixed finite difference.

\begin{definition}[Mixed finite difference]
\label{ltint:p00:mixed-difference}
For a change of the state~$h$ and a change of the parameters~$\eta$, the \emph{mixed finite difference} is
\[
 \Delta_{x,\theta}F=F(x+h;\theta+\eta)-F(x+h;\theta)-F(x;\theta+\eta)+F(x;\theta).
\]
\end{definition}

\begin{example}
If $F(x;\theta)=a(x)+b(\theta)$, then all terms cancel, and $\Delta_{x,\theta}F=0$: the changes of the state and of the parameters do not interact. For the product $F(x;\theta)=\theta x$, the mixed difference equals $\eta h$.
\end{example}

\begin{theorem}[Integral formula for the interaction]
\label{ltint:p00:src:a01:thm:mixed}
Let the rectangle $z(s,t)=(x+sh,\theta+t\eta)$, $0\leq s,t\leq1$, be contained in the open domain of the $C^1$ map~$F$, and let the mixed derivative $D_\theta(D_xF)$ exist and be continuous in a neighborhood of this rectangle.
\begin{enumerate}
 \item The mixed finite difference equals
 \begin{equation}
 \label{ltint:p00:src:a01:eq:mixed}
  \Delta_{x,\theta}F=
  \int_0^1\int_0^1
  \bigl[D_\theta(D_xF)(z(s,t))\,\eta\bigr]h\,dt\,ds.
 \end{equation}
 \item If the norm of the indicated bilinear map on the rectangle does not exceed $M_{x\theta}$, then
 \[
  \|\Delta_{x,\theta}F\|
  \leq M_{x\theta}\|h\|\|\eta\|.
 \]
 \item An analogous formula for two directions $h,k$ of one state holds on an admissible parallelogram $x+sh+tk$. For it, it suffices that the required mixed derivative in $s,t$ of the function $F(x+sh+tk)$ exist and be continuous; the estimate has the form $M\|h\|\|k\|$ for a corresponding bound~$M$ of the bilinear norm.
\end{enumerate}
\end{theorem}
\begin{proof}
\textit{Item~1.} First we apply the fundamental theorem of calculus in $s$ to the difference of increments in the state. Inside the resulting integral, we apply it in $t$ to the derivative with respect to the state evaluated on~$h$. Continuity ensures integrability.

\textit{Item~2.} A double application of the estimate for the norm of an integral gives the bound.

\textit{Item~3.} The proof is the same after substituting a parallelogram for the rectangle.
\end{proof}

For attention, the change of the weights and of the values must be accounted for simultaneously. Below we use the following notation:
\begin{itemize}
 \item $F_i$ is the aggregation space of the given head at position~$i$ (Definition~\ref{ltint:p00:f03});
 \item $H$ is the set of heads.
\end{itemize}

\begin{theorem}[Finite difference of aggregates]
\label{ltint:p00:src:a04:thm:delta}
Let two computations of a head be given in consistent spaces with nonempty masks $J,J'$, weights $a_j,a'_j$, values $v_j,v'_j$, and aggregates $Z,Z'$. The comparison is made on the set of positions $K=J\cup J'$; here $K$ is a set of positions, not a key matrix. The weights outside the corresponding mask are completed by zeros, and the values by arbitrary explicitly chosen extensions. Put $\Delta a_j=a'_j-a_j$, $\Delta v_j=v'_j-v_j$, and $\Delta Z=Z'-Z$.
\begin{enumerate}
 \item The change of the aggregate is written in three equivalent ways:
 \begin{align}
  \Delta Z&=\sum_{j\in K}(a_j\Delta v_j+\Delta a_j v_j+
                               \Delta a_j\Delta v_j),\label{ltint:p00:src:a04:eq:delta}\\
  &=\sum_{j\in K}(a'_j\Delta v_j+\Delta a_j v_j),\nonumber\\
  &=\sum_{j\in K}(a_j\Delta v_j+\Delta a_j v'_j).\nonumber
 \end{align}
 \item The sum of the changes of the weights is zero: $\sum_{j\in K}\Delta a_j=0$.
 \item Therefore $\sum\Delta a_jv_j=\sum\Delta a_j(v_j-c)$ for any $c\in F_i$.
\end{enumerate}
\end{theorem}
\begin{proof}
\textit{Item~1.} Substitute $a'_j=a_j+\Delta a_j$, $v'_j=v_j+\Delta v_j$, expand the product, and regroup the terms.

\textit{Item~2} follows from the normalization of both weight rows, and \textit{Item~3} follows from Item~2.
\end{proof}

The result of the finite comparison does not depend on the extension of the values at forbidden positions, although individual terms may depend on it.

For a fixed mask, the aggregate of the positive branch is differentiable, and its derivative is expressed through the derivatives of the logarithms of the potentials and the derivatives of the values.

\begin{theorem}[Total differential of attention]
\label{ltint:p00:f10}
Let the set $J$ be fixed, let $E$ be a finite-dimensional space of continuous arguments of the row of position~$i$ with a declared norm, and let $U\subset E$ be an open domain. Let the maps $w_j:U\to(0,\infty)$ and $v_j:U\to F_i$ be of class~$C^1$. For a point $x\in U$ and a direction $\xi\in E$ put
\begin{align*}
 h_j&=D(\log w_j)(x)[\xi]=Dw_j(x)[\xi]/w_j(x) &&\text{--- change of the logarithm of the potential},\\
 dv_j&=Dv_j(x)[\xi] &&\text{--- change of the value}.
\end{align*}
\begin{enumerate}
 \item The total Fr\'echet derivative of the aggregate equals
 \begin{equation}
  \label{ltint:p00:src:a04:eq:differential}
  DZ(x)[\xi]=\sum_{j\in J}a_j\,dv_j+
               \sum_{j\in J}a_j(v_j-Z)h_j.
 \end{equation}
 \item For ordinary softmax, $h_j=Ds_{ij}(x)[\xi]$.
\end{enumerate}
\end{theorem}
\begin{proof}
\textit{Item~1.} Differentiating $a_j=w_j/\sum_k w_k$ gives $da_j=a_j(h_j-\sum_k a_kh_k)$. We differentiate a finite sum of bilinear products: $dZ=\sum a_j\,dv_j+\sum v_j\,da_j$. Substitution and centering give~\eqref{ltint:p00:src:a04:eq:differential}. Continuity of the derivatives of the components ensures class~$C^1$.

\textit{Item~2.} For $w_j=\exp(s_{ij})$, the logarithm of the potential equals the score.
\end{proof}

The derivative of softmax is a particular case of this formula \cite{p00-gao2018softmax}. For a general differentiable normalizer, the derivative of the normalizer itself is used, not the logarithms of the potentials. A change of the mask requires a finite comparison.

The output of attention is obtained from the aggregates of the heads by an output projection (Definition~\ref{ltint:p00:f05}). Its contribution to the change of the output is written out in the same way as for the aggregate.

\begin{proposition}[Difference and differential of the projection]
\label{ltint:p00:src:a04:prop:output}
Let the output of position~$i$ be given by the affine projection $Y_i=O_iZ_i^\oplus+b_i$.
\begin{enumerate}
 \item For two consistent affine computations,
 \begin{equation}
  \Delta Y_i=O_i\Delta Z_i^\oplus+\Delta O_i Z_i^\oplus+
               \Delta O_i\Delta Z_i^\oplus+\Delta b_i.\label{ltint:p00:src:a04:eq:output-delta}
 \end{equation}
 \item For a joint differentiable parameterization,
 \begin{equation}
  dY_i=O_i\,dZ_i^\oplus+(dO_i)Z_i^\oplus+db_i.\label{ltint:p00:src:a04:eq:output-diff}
 \end{equation}
 \item For fixed $O_i,b_i$ and the embedding of an individual head $\iota_h$,
 \[
  \|\Delta Y_i\|\leq\sum_{h\in H}\|O_i\iota_h\|\,\|\Delta Z_i^{(h)}\|.
 \]
\end{enumerate}
Here $\Delta$ denotes the difference of the quantities of the second and the first computation, $Z_i^{(h)}$ is the component of head~$h$ in the product~$Z_i^\oplus$, and $\iota_h$ is the embedding of this component into the product. For a nonlinear merging operator depending on states and parameters, the full chain rule is applied.
\end{proposition}
\begin{proof}
\textit{Items~1 and~2.} We expand the product and apply the rule for differentiating a bilinear map.

\textit{Item~3.} For a fixed projection, linearity gives the sum of $O_i\iota_h\Delta Z_i^{(h)}$; we apply the triangle inequality. For a nonlinear map, the total derivative is used.
\end{proof}

A shared parameter enters the computation several times, once for each head of its group. Therefore the derivative with respect to it is the sum of the derivatives with respect to the individual uses.

\begin{theorem}[Differential with respect to a shared parameter]
\label{ltint:p00:src:a04:thm:sharing}
Let $g:H\to P$ be the map from heads to groups of shared parameters, as in Definition~\ref{ltint:p00:f05}. Consider the formal space of separate copies, in which each head has its own copy of the parameter of its group, and the linear map $C_{\mathrm{share}}$ that repeats the parameter of a group at all its consumers. Let $F(\theta)=F_{\mathrm{ind}}(C_{\mathrm{share}}\theta)$, where the remaining parameters are included identically, and $F_{\mathrm{ind}}$ is a differentiable computation as a function of the separate copies.
\begin{enumerate}
 \item The derivative with respect to the shared parameters equals
 \begin{equation}
  \label{ltint:p00:src:a04:eq:sharing}
  DF(\theta)[\delta\theta]=
  DF_{\mathrm{ind}}(C_{\mathrm{share}}\theta)[C_{\mathrm{share}}\delta\theta].
 \end{equation}
 \item If $\iota_p$ and $\iota_h$ are the embeddings of the parameter of group~$p$ and of its copy at head~$h$, then
 \[
  C_{\mathrm{share}}\iota_p\xi=\sum_{h:g(h)=p}\iota_h\xi.
 \]
 \item The derivative with respect to a group is the sum of the corresponding blocks of the derivative with respect to the copies, applied to one direction~$\xi$.
\end{enumerate}
\end{theorem}
\begin{proof}
\textit{Item~1} is the chain rule for a linear map. \textit{Item~2} is verified componentwise. \textit{Item~3} follows from Items~1 and~2 and the linearity of the derivative.
\end{proof}

The norms of individual contributions do not exclude their mutual cancellation.

\subsection{Structural and Causal Interventions}
\label{ltint:p00:interventions}

This section introduces interventions, that is, admissible changes of declared parts of the computation. Comparing the computation before and after an intervention makes it possible to distinguish the information available in the state from its actual use. In such a comparison, a substitution at one input of an operator must not implicitly replace its other arguments. Definition~\ref{ltint:p00:f11} introduces the mechanism and the intervention; Propositions~\ref{ltint:p00:src:a06:prop:intervention} and~\ref{ltint:p00:src:a06:prop:order} describe the composition of interventions and the commutation of independent assignments. Then we introduce contribution multipliers and the configuration function (Definitions~\ref{ltint:p00:src:a06:def:gate} and~\ref{ltint:p00:src:a06:def:configuration}), and Theorem~\ref{ltint:p00:src:a06:thm:mobius} decomposes the configuration function into interaction coefficients. Finally, an intervention is transported to another description of the computation (Definition~\ref{ltint:p00:f12}). Proposition~\ref{ltint:p00:src:a09:prop:composition}, Theorem~\ref{ltint:p00:src:a09:thm:mincard}, Propositions~\ref{ltint:p00:src:a09:prop:ablation} and~\ref{ltint:p00:src:a09:prop:mean}, and Theorem~\ref{ltint:p00:src:a09:thm:joint} show that the transport preserves composition, the minimal cardinality of a satisfying configuration, constant, projection, and mean ablations, and joint laws.

An intervention changes the computation itself, not its input: for example, it replaces one operator by another, switches off the contribution of a head, or shifts the parameters. Therefore it is specified as a map on the set of complete descriptions of the computation, which are called mechanisms.

\begin{definition}[Structural intervention]
\label{ltint:p00:f11}
A \emph{mechanism} includes an architecture profile, parameters, computation operators, their interfaces, and their domains of definition. Let $\mathfrak M_\alpha$ be the set of admissible mechanisms of type~$\alpha$. An \emph{intervention} is a map
\[
 I:D_I\subseteq\mathfrak M_\alpha\longrightarrow\mathfrak M_\beta .
\]
Here
\begin{itemize}
 \item $\alpha$ and $\beta$ are types of mechanisms; a type may specify a profile and restrictions on interfaces;
 \item $D_I$ is the domain of admissibility of the operation;
 \item $\mathfrak M_\beta$ is the set of admissible mechanisms of the output type;
 \item $I(m)$ is the changed mechanism, not its output on a single input.
\end{itemize}
An intervention is defined only on its domain of admissibility, so it is also called a \emph{partial operation}. An operation is called \emph{total} if its domain of admissibility coincides with the whole set of mechanisms of its type.

In a \emph{structural intervention}, the operation changes a declared part of the mechanism of the computation or of the profile. A parametric shift within a fixed profile is also an operation on a mechanism, but it should be distinguished from a discrete change of structure. When outputs are compared, a common observable interface is declared separately.
\end{definition}

\begin{example}
Replacing the normalization operator in one block by another operator is a structural intervention: it changes the profile. Changing the value of one parameter while preserving the profile is a parametric shift. Both interventions carry a mechanism to a mechanism, not an input to an output.
\end{example}

Interventions can be performed one after another. The composition of partial operations is defined where each next operation is applicable to the result of the previous one.

\begin{proposition}[Composition of interventions]
\label{ltint:p00:src:a06:prop:intervention}
Let $I$ and $J$ be partial operations compatible in types: the output type of~$I$ coincides with the input type of~$J$.
\begin{enumerate}
 \item The domain of definition of the composition equals
 \[
  D_{J\circ I}=\{m\in D_I:I(m)\in D_J\}.
 \]
 \item The composition of three compatible partial operations is associative, including the coincidence of the domains of definition.
 \item The identity operation on each type is the unit of composition.
 \item On a fixed set $\mathfrak M$, the total endomorphisms form a monoid, and a family of total operations that contains the unit and is closed under composition forms a submonoid.
\end{enumerate}
\end{proposition}
\begin{proof}
\textit{Item~1} is the definition of the composition of partial maps. \textit{Item~2.} Both groupings of three operations $I,J,K$ are defined exactly at those $m$ for which $I(m)$, $J(I(m))$, and $K(J(I(m)))$ successively exist, and they give the same result. \textit{Items~3 and~4} follow from the ordinary composition of functions.
\end{proof}

Many interventions assign a value to one element of the computation, for example to one position or one head. If the assignments affect different elements, their order does not matter.

\begin{definition}[Assignment and word of operations]
\label{ltint:p00:assignment}
Let $J$ be a set of \emph{slots}, that is, named places to which a value can be assigned, and let $G_j$ be the set of values of slot~$j$. An \emph{assignment} $R_a^v$ is a map of the full product $\prod_{j\in J}G_j$ to itself that replaces only the coordinate~$a$ by a fixed value $v\in G_a$. A \emph{word} of operations is a finite sequence of operations applied in order; the \emph{result of the word} is the composition of these operations.
\end{definition}

\begin{proposition}[Independent assignments and order]
\label{ltint:p00:src:a06:prop:order}
Let $R_a^v$, $R_b^w$ be assignments on the full product $\prod_{j\in J}G_j$.
\begin{enumerate}
 \item Assignments to different slots commute:
 \[
  R_a^v\circ R_b^w=R_b^w\circ R_a^v \qquad(a\ne b).
 \]
 \item Of two assignments to one slot, the last one takes effect:
 \[
  R_a^v\circ R_a^w=R_a^v .
 \]
 \item On a narrowed domain of admissibility, the equality of Item~1 is preserved on the common domain of the two compositions. The equality of partial maps requires the coincidence of their domains.
 \item If operations pairwise commute on a set closed under them, then the result of a finite word of them does not depend on the permutation of the operations.
\end{enumerate}
\end{proposition}
\begin{proof}
\textit{Items~1--3} are verified componentwise. \textit{Item~4.} Any permutation of a finite word decomposes into a sequence of adjacent exchanges, and each exchange of commuting operations preserves the result. For partial operations, this argument is valid only when the corresponding intermediate computations are defined.
\end{proof}

Many operators of a transformer sum contributions: the residual connection adds the bypass branch to the outputs of the block, and the output of attention is composed of the contributions of heads. To switch off individual contributions, each contribution is multiplied by a multiplier equal to zero or one.

\begin{definition}[Contribution multipliers]
\label{ltint:p00:src:a06:def:gate}
For a finite set $J$, consider the family of operators
\[
 H_g(x)=R(x)+b(x)+\sum_{j\in J}g_j C_j(x).
\]
Here
\begin{itemize}
 \item $R(x)$ is the retained branch, in particular the identity residual connection;
 \item $b(x)$ is the retained common contribution;
 \item $C_j(x)$ is an individual contribution in a common linear output space;
 \item $g_j\in\{0,1\}$ is the \emph{contribution multiplier} (gate).
\end{itemize}
All branches are defined on the input under consideration and do not change when $g$ is switched.
\end{definition}

\begin{proposition}[Exact effect of switching off]
\label{ltint:p00:src:a06:prop:gate}
Let $S\subseteq J$ be the set of contributions to be switched off, let $g=\mathbf1_{J\setminus S}$ be the configuration of multipliers in which the contributions from~$S$ are switched off, and let $\mathbf1$ be the configuration in which all contributions are switched on.
\begin{enumerate}
 \item Switching off leaves the sum of the remaining contributions:
 \begin{equation}
  H_g(x)=R(x)+b(x)+\sum_{j\notin S}C_j(x).\label{ltint:p00:src:a06:eq:gate-keep}
 \end{equation}
 \item The effect of switching off equals the sum of the switched-off contributions with the minus sign:
 \begin{equation}
  H_g(x)-H_{\mathbf1}(x)=-\sum_{j\in S}C_j(x).\label{ltint:p00:src:a06:eq:gate}
 \end{equation}
 \item For real multipliers $g,g'$, the difference equals
 \[
  H_{g'}(x)-H_g(x)=\sum_j(g'_j-g_j)C_j(x).
 \]
 \item If the branches are of class $C^1$ on a common domain, then the formula of Item~3 specifies a continuously differentiable extension in the state and the multipliers.
\end{enumerate}
\end{proposition}
\begin{proof}
\textit{Items~1--3.} It suffices to split the finite sum into the retained and the switched-off terms. \textit{Item~4.} For real multipliers, regularity follows from the smoothness of scalar multiplication and of finite summation.
\end{proof}

Realizability of intermediate values of the multipliers by the original discrete profile is not assumed in Item~4.

Several interventions can be performed together. A configuration is a set of interventions to be performed, and the configuration function assigns to each admissible configuration the observation after it is performed. This function shows how interventions act together.

\begin{definition}[Admissible configuration function]
\label{ltint:p00:src:a06:def:configuration}
Let
\begin{itemize}
 \item $E$ be a finite set of labels of interventions;
 \item $\mathcal D\subseteq 2^E$ be the set of \emph{admissible configurations};
 \item $m$ be the original mechanism.
\end{itemize}
For each configuration $S\in\mathcal D$, an admissible word of operations with labels from $S$ is fixed (Definition~\ref{ltint:p00:assignment}), including the order and the resolution of conflicts. Denote by $m_S$ the result of executing this word. The \emph{configuration function} is
\[
 f:\mathcal D\longrightarrow Y,\qquad f(S)=q(m_S),
\]
where
\begin{itemize}
 \item $q$ is one declared observation on a common computational boundary;
 \item $Y$ is a real vector space.
\end{itemize}
If $\varnothing\in\mathcal D$, the empty word gives $m_\varnothing=m$.
\end{definition}

When all configurations are admissible, the configuration function can be decomposed into the contributions of individual interventions, their pairs, triples, and so on. The contribution of a set of interventions beyond the contributions of its parts is called an interaction coefficient.

\begin{definition}[Interaction coefficient]
\label{ltint:p00:interaction-coefficient}
Let $\mathcal D=2^E$. For $T\subseteq E$, the \emph{interaction coefficient} is
\begin{equation}\label{ltint:p00:src:a06:eq:mobius}
 \mu(T)=\sum_{U\subseteq T}(-1)^{|T\setminus U|} f(U).
\end{equation}
The number $|T|$ is called the \emph{order} of the coefficient.
\end{definition}

\begin{theorem}[Finite inversion and additivity]
\label{ltint:p00:src:a06:thm:mobius}
Let $\mathcal D=2^E$, and let $\mu$ be the interaction coefficients~\eqref{ltint:p00:src:a06:eq:mobius}.
\begin{enumerate}
 \item The configuration function is recovered from the coefficients:
 \begin{equation}\label{ltint:p00:src:a06:eq:reconstruction}
  f(S)=\sum_{T\subseteq S}\mu(T),\qquad S\subseteq E.
 \end{equation}
 \item The coefficients are unique among the functions satisfying~\eqref{ltint:p00:src:a06:eq:reconstruction}.
 \item In particular, for distinct $a,b\in E$,
 \begin{align*}
  \mu(\varnothing)&=f(\varnothing),\\
  \mu(\{a\})&=f(\{a\})-f(\varnothing),\\
  \mu(\{a,b\})&=f(\{a,b\})-f(\{a\})-f(\{b\})+f(\varnothing).
 \end{align*}
 \item All coefficients of order at least two are zero if and only if, for all $S\subseteq E$,
 \[
  f(S)=f(\varnothing)+\sum_{a\in S}(f(\{a\})-f(\varnothing)).
 \]
\end{enumerate}
\end{theorem}
The proof is given in Appendix~\ref{ltint:p00:src:a06:thm:mobius:proof}.

If the domain of configurations is incomplete, the formulas apply only on those subcubes of the Boolean cube $2^E$ that are entirely admissible. Commutation of assignments does not guarantee additivity of effects. Zeroing a contribution does not mean physical removal of an element or the absence of other uses of its parameters. Independence of addresses, that is, the fact that interventions affect different slots, does not eliminate joint admissibility constraints.

Consistent interventions are used in causal abstraction \cite{p03b-geiger2025}. If two descriptions of one computation are compared causally, one must transport not only the states but also the operations themselves. The transport of an intervention carries the mechanism of the second description to the first, applies the intervention, and carries the result back.

\begin{definition}[Consistent intervention]
\label{ltint:p00:f12}
Let $I:D_I\subseteq\mathcal M\to\mathcal N$ be an intervention, and let $a:\mathcal M\to\mathcal M'$ and $b:\mathcal N\to\mathcal N'$ be bijections. The \emph{transport of the intervention} is the partial operation $I'$ given by the equalities
\begin{align}
 D_{I'}&=a(D_I),\\
 I'(m')&=b\bigl(I(a^{-1}(m'))\bigr),\qquad m'\in D_{I'},
 \label{ltint:p00:src:a09:eq:intervention}
\end{align}
where
\begin{itemize}
 \item $\mathcal M$ and $\mathcal N$ are the types of mechanisms before and after the intervention;
 \item $\mathcal M'$ and $\mathcal N'$ are the corresponding types in the second description;
 \item $D_I$ and $D_{I'}$ are the domains of definition of the intervention and of its transport.
\end{itemize}
\end{definition}

\begin{proposition}[Transport of a composition]
\label{ltint:p00:src:a09:prop:composition}
Let $I_1:\mathcal M\rightharpoonup\mathcal N$ and $I_2:\mathcal N\rightharpoonup\mathcal P$ be partial operations, let $a:\mathcal M\to\mathcal M'$, $b:\mathcal N\to\mathcal N'$, and $c:\mathcal P\to\mathcal P'$ be bijections, and let $I'_1$ and $I'_2$ be the transports of $I_1$ and $I_2$ by Definition~\ref{ltint:p00:f12} for the pairs of bijections $(a,b)$ and $(b,c)$.
\begin{enumerate}
 \item The transport of a composition is the composition of the transports:
 \begin{align}
  D_{I'_2\circ I'_1}&=a(D_{I_2\circ I_1}),\\
  I'_2\circ I'_1&=c\circ(I_2\circ I_1)\circ a^{-1}.
  \label{ltint:p00:src:a09:eq:composition}
 \end{align}
 \item The transport of the identity operation is the identity.
 \item These equalities extend to an arbitrary finite sequence of consistent operations.
\end{enumerate}
\end{proposition}
\begin{proof}
\textit{Item~1.} The point $a(m)$ belongs to the domain of the composition if and only if $m\in D_{I_1}$ and $b(I_1(m))\in b(D_{I_2})$. The latter is equivalent to the condition $I_1(m)\in D_{I_2}$. On this domain, the intermediate maps $b$ and $b^{-1}$ cancel in the composition. \textit{Item~2.} For the identity operation, $a$ and $a^{-1}$ cancel. \textit{Item~3} follows by induction on the number of operations.
\end{proof}

To compare two descriptions of one model, it is convenient to specify explicitly the task on which the observation is made, and not to require the values of the observation to be vectors.

\begin{definition}[Configuration and observation]
\label{ltint:p00:src:a09:def:configuration}
For a fixed model $M$ and a task $p$, specify a finite set of named interventions $E$, a family of admissible configurations $\mathcal D\subseteq 2^E$, and, for each configuration $S\in\mathcal D$, an operation $I_S$ defined on~$M$. The \emph{configuration observation} is the function
\[
 v_M(S,p)=O(I_S(M),p),\qquad S\in\mathcal D,
\]
where
\begin{itemize}
 \item $I_S$ is the operation of the configuration $S$, including a given order of operations or a joint way of performing them;
 \item $O$ is an observation with a declared space of values $V$.
\end{itemize}
If the empty configuration is admissible, it corresponds to the original model.
\end{definition}

The configuration observation differs from the configuration function of Definition~\ref{ltint:p00:src:a06:def:configuration} in three respects: the task~$p$ is indicated explicitly, the values need not lie in a vector space, and the operation of a configuration may perform the interventions jointly, and not only as a word.

One often asks how many interventions are needed for an observation to acquire a given property, for example for the model's answer to change. The smallest such number is called the minimal cardinality of a satisfying configuration.

\begin{definition}[Minimal cardinality of a satisfying configuration]
\label{ltint:p00:src:a09:def:mincard}
Let $Q_p:V\to\{\text{true},\text{false}\}$ be an arbitrary predicate of the observation. Define
\begin{align}
 \mathcal D_Q&=\{S\in\mathcal D:Q_p(v_M(S,p))\},\\
 m_Q&=\min\{|S|:S\in\mathcal D_Q\}\in\mathbb N\cup\{\infty\},
 \label{ltint:p00:src:a09:eq:mincard}
\end{align}
with the convention $\min\varnothing=\infty$. The configurations in $\mathcal D_Q$ are called \emph{satisfying}. A configuration is \emph{minimal by cardinality} if it belongs to $\mathcal D_Q$ and has cardinality $m_Q$. A configuration is \emph{minimal by inclusion} if it belongs to $\mathcal D_Q$ and none of its proper subsets belongs to $\mathcal D_Q$.
\end{definition}

\begin{example}
Let $E=\{a,b,c\}$, let all configurations be admissible, and let the predicate hold exactly on $\{a,b\}$, $\{c\}$, and all their supersets. Then $m_Q=1$, the unique configuration of minimal cardinality is $\{c\}$, and there are two minimal by inclusion: $\{c\}$ and $\{a,b\}$.
\end{example}

If two descriptions of a model are consistent, then consistent configurations satisfy the predicate simultaneously. The following theorem derives from this that the minimal cardinality and all characteristics related to it do not depend on the description.

\begin{theorem}[Invariance of the configuration characteristic]
\label{ltint:p00:src:a09:thm:mincard}
Let $\pi:E\to E'$ be a bijection, $\pi_*S=\{\pi(i):i\in S\}$, and $\mathcal D'=\pi_*\mathcal D$. For the corresponding models, tasks, and operations, let there exist a map $c:V\to V'$ such that for each admissible $S$
\begin{align*}
 v'_{M'}(\pi_*S,p')&=c(v_M(S,p)),\\
 Q'_{p'}(c(v_M(S,p)))&\Longleftrightarrow Q_p(v_M(S,p)).
\end{align*}
Then
\begin{enumerate}
 \item the satisfying configurations are carried into one another, and the sets of their cardinalities and the minimal cardinalities coincide:
 \begin{align}
  \mathcal D'_{Q'}&=\pi_*\mathcal D_Q,\\
  \{|S'|:S'\in\mathcal D'_{Q'}\}&=\{|S|:S\in\mathcal D_Q\},\\
  m'_{Q'}&=m_Q;
 \end{align}
 \item the map $\pi_*$ gives a bijection between the configurations of minimal cardinality and a bijection between the configurations minimal by inclusion;
 \item for each $k$, the number of satisfying configurations of cardinality~$k$ is preserved.
\end{enumerate}
\end{theorem}
The proof is given in Appendix~\ref{ltint:p00:src:a09:thm:mincard:proof}.

An ablation replaces the state or a part of it. A \emph{constant ablation} substitutes a fixed value, and a projection ablation applies a linear projection, for example keeps a part of the coordinates and zeros the others. Under a linear change of coordinates, ablations are transported into ablations of the same kind.

\begin{proposition}[Transport of constants and projections]
\label{ltint:p00:src:a09:prop:ablation}
Let $C:X\to X'$ be a linear isomorphism, let $K_a(x)=a$ be a constant ablation, and let $P:X\to X$ be a linear projection, that is, $P^2=P$. Put $P'=CPC^{-1}$. Then
\begin{align*}
 CK_aC^{-1}&=K_{Ca} &&\text{--- a constant ablation goes to a constant one},\\
 CK_0C^{-1}&=K_0 &&\text{--- zeroing goes to zeroing},\\
 (P')^2&=P' &&\text{--- the transported projection is a projection},\\
 C(\mathrm{id}-P)C^{-1}&=\mathrm{id}-P' &&\text{--- the complementary projection is transported likewise}.
\end{align*}
\end{proposition}
\begin{proof}
The first equality follows by substitution. Linearity gives $C0=0$, whence the second. For a projection, the cancellation of $C^{-1}C$ leads to $(P')^2=CP^2C^{-1}=P'$. The last equality follows from linearity.
\end{proof}

A \emph{mean ablation} replaces the state by its mean under a declared law. The mean is linear, so the mean ablation is consistent with a linear change of coordinates.

\begin{proposition}[Transport of the mean ablation]
\label{ltint:p00:src:a09:prop:mean}
Let $H$ be an integrable random variable with values in a finite-dimensional normed space $X$, and let $C:X\to X'$ be a linear isomorphism. When the law of $H$ is transported to the law of $CH$,
\[
 \mathbb E[CH]=C\,\mathbb E[H].
\]
Consequently, replacing the state by its mean is consistent with a linear change of coordinates.
\end{proposition}
\begin{proof}
A continuous linear map commutes with the Bochner integral. Equivalently, in a finite-dimensional space the equality is obtained coordinatewise from the linearity of the integral. When the measure is transported, the change-of-variables formula is applied.
\end{proof}

If both the input and the value substituted in the ablation are transported, then the law of the observation after the ablation does not change.

\begin{theorem}[Transport of the joint law]
\label{ltint:p00:src:a09:thm:joint}
Let $(X,A)$ be a random pair, where $X$ specifies the input and $A$ is the value used in the ablation. Let $\tau,C$ be measurable maps of the corresponding inputs and values, and let $v,v'$ be measurable observations after the ablation. Assume that
\[
 v'(\tau(x),C(a))=v(x,a)
\]
for almost all pairs $(x,a)$ with respect to the joint law of $(X,A)$, and that the law of the new pair $(X',A')$ equals the image of the joint law of $(X,A)$ under the map $(x,a)\mapsto(\tau(x),C(a))$. Then
\[
 \operatorname{Law}(v'(X',A'))=\operatorname{Law}(v(X,A)).
\]
\end{theorem}
\begin{proof}
On the original probability space, put $X'=\tau(X)$ and $A'=C(A)$. The resulting observations are equal almost surely, so their laws coincide. The conclusion depends only on the joint law of the new pair, so it holds for any representation of it.
\end{proof}

Physical admissibility of a particular donor replacement, that is, of the substitution of a value computed on another input, does not follow from the coincidence of observations. For a consistent computation under Theorem~\ref{ltint:p00:src:a08:thm:compatibility}, and under transport of the input measure, the corresponding joint laws are preserved. The mean ablation is also transported by an affine map when the means exist, but not by an arbitrary nonlinear map. Finite vector differences transform linearly under affine agreement, and the norms are preserved in the transported metric. A transported zeroing is not necessarily a zeroing of the coordinate of the same name.

\subsection{Output Interfaces and Probabilistic Laws}
\label{ltint:p00:law}

This section defines how an instance produces an answer and which probabilistic law governs text generation. The observable output of an instance is determined by its output readout (Definition~\ref{ltint:p00:f01}). First we distinguish the selection of a token (Definitions~\ref{ltint:p00:f13} and~\ref{ltint:p00:src:a07:def:greedy}) from the conditional probability of the next token (Definitions~\ref{ltint:p00:src:a07:def:kernel} and~\ref{ltint:p00:src:a07:def:softmax}); the margin (Definition~\ref{ltint:p00:src:a07:def:margin}) determines how stable the selection is (Lemma~\ref{ltint:p00:src:a07:lem:half} and Corollary~\ref{ltint:p00:margin-robust}). Then we introduce the joint record of the computation and the finite generation protocol (Definitions~\ref{ltint:p00:src:a10:def:joint} and~\ref{ltint:p00:src:a10:def:protocol}). Theorem~\ref{ltint:p00:f14} constructs the joint law of a finite autoregression, Theorem~\ref{ltint:p00:src:a10:thm:posterior} gives the conditional law after a prefix is observed, and Propositions~\ref{ltint:p00:f15} and~\ref{ltint:p00:kl-chain} bound the distance between two generation laws. At the end we specify the conditions under which a finite program is realized by one instance (Definitions~\ref{ltint:p00:working-program} and~\ref{ltint:p00:src:a11:def:components}), and we prove finite interpolation (Theorem~\ref{ltint:p00:f16}) and the satisfiability of these conditions in a concrete profile (Theorem~\ref{ltint:p00:src:a11:thm:bridge}). In this section the token alphabet of the profile is denoted by $\mathcal A_{\rm tok}=\mathcal A$.

Deterministic decoding converts the state at a chosen boundary into a single token in two moves. First the output readout gives an output representation, for example a vector of logits, and then a selection rule takes a token from it.

\begin{definition}[Decoding interface]
\label{ltint:p00:f13}
Deterministic decoding is specified by the maps
\begin{align*}
 R&:H\to Z,\\
 d&:Z\to {\mathcal A_{\mathrm{tok}}},\\
 D&=d\circ R:H\to {\mathcal A_{\mathrm{tok}}}.
\end{align*}
Here
\begin{itemize}
\item $H$ is the declared domain of states at the chosen computational boundary;
\item $Z$ is the space of output representations;
\item ${\mathcal A_{\mathrm{tok}}}$ is a finite nonempty token alphabet, including the end-of-sequence token EOS if the protocol provides for it;
\item $R$ is the \emph{output readout}; its continuity is assumed where it is used;
\item $d$ is the rule of discrete selection;
\item $D$ is the composite \emph{deterministic decoder}.
\end{itemize}
\end{definition}

The simplest selection rule takes the token with the greatest preference.

\begin{definition}[Maximum selection and its uniqueness]
\label{ltint:p00:src:a07:def:greedy}
Let $s:H\to\mathbb R^{\mathcal A_{\mathrm{tok}}}$ be a family of real preference functions, and let $s_b(h)$ be the \emph{preference} of the token $b$ in the state~$h$, for example its logit. The decoder $D$ performs \emph{maximum selection} if
\[
 s_b(h)\le s_{D(h)}(h)\qquad(h\in H,\ b\in {\mathcal A_{\mathrm{tok}}}).
\]
A token $a$ is the \emph{unique argmax} in the state $h$ if
\[
 s_a(h)>s_b(h)\qquad(b\in {\mathcal A_{\mathrm{tok}}}\setminus\{a\}).
\]
For several maxima, a separate tie-breaking rule is specified. We will also call such a deterministic maximum selection greedy decoding. Hardmax is understood as a point distribution concentrated on the selected token.
\end{definition}

Probabilistic decoding chooses a token at random, with probabilities that depend on the state.

\begin{definition}[Stochastic kernel]
\label{ltint:p00:src:a07:def:kernel}
A \emph{stochastic kernel} is specified by a family
\begin{align*}
 K&:H\to\mathbb R^{\mathcal A_{\mathrm{tok}}},\\
 K(h,a)&\ge0,\\
 \sum_{a\in {\mathcal A_{\mathrm{tok}}}}K(h,a)&=1.
\end{align*}
Here $K(h,a)$ is the conditional probability of selecting the token $a$ in the state~$h$. For a declared sigma-algebra on $H$, a measurable kernel additionally requires measurability of each coordinate $K(\cdot,a)$.
\end{definition}

The margin shows by how much the preference of the selected token exceeds the preference of a competitor. The larger the margin, the larger the perturbation of preferences that the selection withstands.

\begin{definition}[Pairwise and minimum margins]
\label{ltint:p00:src:a07:def:margin}
The \emph{pairwise margin} is defined by the equality
\[
 m_{ab}(h)=s_a(h)-s_b(h).
\]
For a nonempty set of competitors, define the \emph{minimum margin}
\[
 m_a(h)=\min_{b\ne a}m_{ab}(h).
\]
Here $a$ is the token under consideration, and $b$ is a \emph{competitor}, that is, any other token. In the absence of competitors, the real minimum is not introduced.
\end{definition}

\begin{lemma}[Change of margins]
\label{ltint:p00:src:a07:lem:half}
Let $z,w\in\mathbb R^{\mathcal A_{\mathrm{tok}}}$ be consistent preference vectors, let $\delta_b=w_b-z_b$, and let the margins of the vectors be defined as in Definition~\ref{ltint:p00:src:a07:def:margin}: $m_{ab}(z)=z_a-z_b$.
\begin{enumerate}
 \item Pairwise margins change by the difference of the perturbations:
 \[
  m_{ab}(w)=m_{ab}(z)+\delta_a-\delta_b .
 \]
 \item If in $z$ the maximum is attained only at the token $a$, then this unique maximum is preserved in $w$ if and only if all new pairwise margins $m_{ab}(w)$, $b\ne a$, are positive.
 \item For a unique maximum in $z$, it suffices for its preservation that
 \[
  |\delta_a-\delta_b|<m_{ab}(z)\qquad(b\ne a).
 \]
 \item In the presence of competitors, $\|\delta\|_\infty\le\varepsilon$ implies
 \[
  m_a(w)\ge m_a(z)-2\varepsilon.
 \]
\end{enumerate}
\end{lemma}
\begin{proof}
\textit{Item~1} is obtained by expanding the difference $w_a-w_b$. \textit{Item~2} is a reformulation of the definition of a unique argmax. \textit{Item~3} follows from Items~1 and~2. \textit{Item~4} follows from the estimate $|\delta_a-\delta_b|\le2\varepsilon$ and passage to the minimum.
\end{proof}

\begin{definition}[Softmax with temperature]
\label{ltint:p00:src:a07:def:softmax}
For a finite nonempty ${\mathcal A_{\mathrm{tok}}}$, logits $z\in\mathbb R^{\mathcal A_{\mathrm{tok}}}$, and a temperature $\tau>0$, the \emph{softmax with temperature} is given by the formula
\[
 p_a^\tau(z)=\frac{\exp(z_a/\tau)}{\sum_{b\in {\mathcal A_{\mathrm{tok}}}}\exp(z_b/\tau)}.
\]
Here
\begin{itemize}
\item $z_a$ is the logit of the token $a$;
\item $p_a^\tau(z)$ is the probability of the token $a$ when sampling at random from the given distribution.
\end{itemize}
\end{definition}

\begin{example}
If $s(h)$ is the vector of logits in the state~$h$, then $K(h,a)=p_a^\tau(s(h))$ is a stochastic kernel in the sense of Definition~\ref{ltint:p00:src:a07:def:kernel}: its values are positive and sum to one.
\end{example}

Lemma~\ref{ltint:p00:src:a07:lem:half} gives a simple bound on the admissible perturbation of preferences, and this bound is sharp.

\begin{corollary}[Stability of a unique maximum]
\label{ltint:p00:margin-robust}
Let in a preference vector $z$ the maximum be attained only at the token~$a$, let competitors exist, and let $w=z+\delta$.
\begin{enumerate}
 \item If $2\|\delta\|_\infty<m_a(z)$, then in $w$ the unique maximum is still attained at~$a$.
 \item In the full space of independent preferences with the norm $\ell^\infty$, this bound is sharp: decreasing the coordinate of the winner and increasing the coordinate of the nearest competitor by half of the margin creates a tie.
\end{enumerate}
\end{corollary}
\begin{proof}
\textit{Item~1.} By Item~4 of Lemma~\ref{ltint:p00:src:a07:lem:half} with $\varepsilon=\|\delta\|_\infty$ we have $m_a(w)\ge m_a(z)-2\|\delta\|_\infty>0$, and by Item~2 of the lemma the maximum is preserved.

\textit{Item~2.} Let $b$ be the nearest competitor, that is, $m_{ab}(z)=m_a(z)$. Take $\delta_a=-m_a(z)/2$, $\delta_b=m_a(z)/2$, and zero for the other coordinates. Then $\|\delta\|_\infty=m_a(z)/2$, and by Item~1 of the lemma $m_{ab}(w)=0$.
\end{proof}

For a bounded domain of states, Corollary~\ref{ltint:p00:margin-robust} gives a sufficient bound in the space of preferences, and not necessarily an attainable perturbation. The relation between the margin and the robustness of classification is considered in \cite{p00-hein2017formal}. A unique maximum does not mean probability one. A common shift of the logits does not change softmax.

Text generation is random. Besides the output, it is useful to have the law of all quantities of the computation at once: the parameters, the initial prefix, the interventions, the internal states, and the observations. The joint record assembles them into one random variable.

\begin{definition}[Joint record of the computation]
\label{ltint:p00:src:a10:def:joint}
On a probability space $(\Omega,\mathcal F,\mathbb P)$, consider common measurable data $Z:\Omega\to\mathcal Z$ and the computation for a fixed admissible profile
\begin{align*}
 H_{\ell+1}&=F_{\ell,n}(H_\ell,Z,\eta_\ell) &&\text{--- the transition through a step},\\
 W&=(Z,(\eta_\ell)_\ell,(H_\ell)_\ell,O) &&\text{--- the \emph{joint record}},\\
 \nu&=W_*\mathbb P &&\text{--- its law},
\end{align*}
where
\begin{itemize}
 \item $Z$ includes the parameters $\theta$, the initial prefix $p_0$, the configuration of interventions $I$, and other declared common data;
 \item $H_\ell$ is the typed internal state at boundary~$\ell$;
 \item $\eta_\ell$ is additional data of the step, if it is used;
 \item $O$ is a declared tuple of measurable observations;
 \item $\nu$ is the joint law of the record $W$, and the asterisk denotes the image of a measure.
\end{itemize}
The parameters $\theta$ are preserved on all prefixes of one instance. Measurability of the inputs and operators on their measurable admissible domains is assumed, as is admissibility of the computation almost surely. Neither the common nor the additional data are assumed to be independent. For variable lengths or a finite family of profiles, the record belongs to the disjoint union of the corresponding typed spaces, equipped with a measurable structure slice by slice.
\end{definition}

Text generation proceeds in steps: at each step the next symbol is chosen from the common data and the already generated history. So that all records have one length~$T$, a service padding symbol is appended after stopping.

\begin{definition}[Finite generation protocol]
\label{ltint:p00:src:a10:def:protocol}
Let $\mu=\operatorname{Law}(Z)$, let $T\geq0$ be a finite \emph{horizon}, and let $0\leq c(z)\leq T$ be a measurable integer bound on the number of steps. For the initial length $n_0(z)$ and the length of the context window $C$, it is assumed that $n_0(z)+c(z)\leq C$. Introduce
\begin{align*}
 A&=\mathcal A_{\mathrm{tok}}\cup\{\bot\},\\
 k(z,h,a)&\geq0,\\
 \sum_{a\in A}k(z,h,a)&=1,
\end{align*}
where
\begin{itemize}
 \item $\mathcal A_{\mathrm{tok}}$ is the finite token alphabet;
 \item $\bot$ is a separate \emph{padding symbol}, which is not a token of the model;
 \item $h$ is the \emph{history}, that is, the generated sequence of symbols, not including the initial prefix;
 \item $k(z,h,a)$ is the conditional probability of the next symbol for common data $z$ and history~$h$.
\end{itemize}
For each fixed $h,a$, the transition is measurable in~$z$. In addition, the following conditions hold on histories $h$ shorter than~$T$:
\begin{enumerate}
 \item before stopping, the mass of padding is zero;
 \item transitions violating the declared admissibility have zero mass;
 \item after the first EOS, if the alphabet provides it, or after $c(z)$ steps are exhausted, the symbol $\bot$ has mass one;
 \item on impossible histories, that is, on histories for which the product of the probabilities of their symbols given~$z$ equals zero, conditions~1--3 are not required and any normalized measurable extension is allowed.
\end{enumerate}
A sequence $y\in A^T$ is called a \emph{record} of the generation.
\end{definition}

The padding symbol merely fixes the length of the record; after stopping, the model is not called. The encoding of an empty initial segment, if it is admissible, is declared separately. The finite protocol does not assert almost sure natural termination for unbounded generation.

The probability of a record is the product of the probabilities of its symbols given the preceding history. The following theorem asserts that this product, together with the law of the common data, specifies a joint probability measure.

\begin{theorem}[Joint measure of a finite autoregression]
\label{ltint:p00:f14}
For $y\in A^T$ put
\begin{align}
 q_z(y)&=\prod_{t=1}^T k(z,y_{<t},y_t),\\
 \kappa(z,E)&=\sum_{y\in E}q_z(y),\\
 J(B)&=\int_{\mathcal Z}\sum_{y\in A^T}\mathbf 1_B(z,y)q_z(y)\,d\mu(z),
 \label{ltint:p00:src:a10:eq:joint-path}
\end{align}
where
\begin{itemize}
 \item $y_{<t}$ is the history before step~$t$;
 \item $E\subseteq A^T$ is a set of records;
 \item $B$ is a measurable set in $\mathcal Z\times A^T$.
\end{itemize}
Then
\begin{enumerate}
 \item $\kappa$ is a measurable probability kernel;
 \item $J$ is a joint probability measure with first marginal $\mu$ and second marginal $P(E)=\int\kappa(z,E)\,d\mu(z)$;
 \item for a measurable $U\subseteq\mathcal Z$
 \[
  J(U\times E)=\int_U\kappa(z,E)\,d\mu(z);
 \]
 \item the prefix law of length $s\leq T$ is obtained by replacing the product in $q_z$ by the product of the first $s$ factors;
 \item the measure is concentrated on admissible records;
 \item the law of the length and of the manner of termination is the image of $J$ under a measurable extraction of these quantities.
\end{enumerate}
\end{theorem}
The proof is given in Appendix~\ref{ltint:p00:f14:proof}.

Before stopping, a transition may be specified by a stochastic kernel (Definition~\ref{ltint:p00:src:a07:def:kernel}) on the actual measurable state. If this state remains random for fixed common data and history, the transition is obtained by integrating the kernel with respect to the actual conditional law of the state. It cannot be replaced by the marginal law of the state. A token kernel does not determine the joint law of all internal states.

Observing an already generated history changes knowledge about the common data, for example about the parameters or about the chosen intervention. The following theorem gives the conditional law of the common data after the history is observed, and the next transition averaged over this law.

\begin{theorem}[Conditional law after a prefix is observed]
\label{ltint:p00:src:a10:thm:posterior}
Let the conditions of Theorem~\ref{ltint:p00:f14} hold, and let $h$ be a history of length $s\le T$. Denote
\begin{align*}
 b_h(z)&=\prod_{t=1}^{s} k(z,h_{<t},h_t),\\
 b(h)&=\int b_h(z)\,d\mu(z),
\end{align*}
where
\begin{itemize}
 \item $b_h(z)$ is the conditional mass of the history $h$ for common data~$z$;
 \item $b(h)$ is its marginal mass.
\end{itemize}
\begin{enumerate}
 \item For $b(h)>0$, the conditional law of $Z$ and the next marginal transition ($s<T$) have the form
 \begin{align}
  \mu_h(U)&=\frac{\int_U b_h(z)\,d\mu(z)}{b(h)},\\
  \bar k(h,a)&=\int k(z,h,a)\,d\mu_h(z).
  \label{ltint:p00:src:a10:eq:posterior}
 \end{align}
 \item For $s<T$, $b(h)>0$, and $\bar k(h,a)>0$, the law after observing $ha$ equals
 \[
  \mu_{ha}(dz)=\frac{k(z,h,a)}{\bar k(h,a)}\,\mu_h(dz).
 \]
 \item On histories of zero marginal mass, that is, for $b(h)=0$, an arbitrary normalized extension of the marginal transition $\bar k(h,\cdot)$ does not change the marginal law of the record.
\end{enumerate}
\end{theorem}
The proof is given in Appendix~\ref{ltint:p00:src:a10:thm:posterior:proof}.

Updating the conditional measure of the common data does not change the parameters of the instance. Averaging the product of conditional transitions over one parameter is in general not equal to the product of the original average transitions \cite{p00-malinin2021uncertainty}. Independence of tokens is not assumed.

To compare two generation laws, we need distances between probability distributions on a finite set.

\begin{definition}[Total variation and relative entropy]
\label{ltint:p00:tv-kl}
For finite probability masses $p,q$ put
\begin{align*}
 \operatorname{TV}(p,q)&=\tfrac12\sum_a|p_a-q_a| &&\text{--- total variation},\\
 \operatorname{KL}(p\Vert q)&=\sum_{a:p_a>0}p_a\ln(p_a/q_a) &&\text{--- relative entropy}.
\end{align*}
The second quantity equals $+\infty$ if $q_a=0$ while $p_a>0$.
\end{definition}

If the conditional distributions of two generations are close at each step, then the laws of entire records are also close. The following proposition bounds the total variation through the stepwise differences.

\begin{proposition}[Total variation through stepwise differences]
\label{ltint:p00:f15}
Let $P,Q$ be laws of horizon $T$ with normalized kernels $k,l$, and let for each step $t$ and each history $h$ of length $t$ the inequality $\operatorname{TV}(k(h),l(h))\leq\tau_t$ hold, where $0\leq\tau_t\leq1$. Then
\[
 \operatorname{TV}(P,Q)\leq1-\prod_{t=0}^{T-1}(1-\tau_t)\leq\min\Bigl\{1,\sum_{t=0}^{T-1}\tau_t\Bigr\}.
\]
\end{proposition}
The proof is given in Appendix~\ref{ltint:p00:f15:proof}.

This bound is proved for more general Borel spaces in \cite[Theorem 2, formula (2.2), with the doubled TV norm]{p01-abate2014}; for an additive variant see \cite{p00-roberts2013couplings}. For relative entropy, the stepwise differences add up.

\begin{proposition}[Relative entropy through stepwise differences]
\label{ltint:p00:kl-chain}
Let $P,Q$ be laws of horizon $T$ with normalized kernels $k,l$, let the conditional masses $k(h)$ and $l(h)$ have the same support, and let $\operatorname{KL}(k(h)\Vert l(h))\le d_t$ for all histories $h$ of length~$t$. Then
\begin{enumerate}
 \item the relative entropy of the laws is at most the sum of the stepwise bounds:
 \[
  \operatorname{KL}(P\Vert Q)\le\sum_t d_t;
 \]
 \item the total variation of the laws is bounded as follows:
 \[
  \operatorname{TV}(P,Q)\le\min\{1,\sqrt{\tfrac12\sum_t d_t}\}.
 \]
\end{enumerate}
\end{proposition}
\begin{proof}
\textit{Item~1.} The logarithm of the ratio of path masses decomposes into the sum of the logarithms of conditional ratios. Taking the average over $P$ gives the sum of conditional KL terms averaged over the prefixes of the law $P$; this is the chain rule for relative entropy \cite{p00-cover2006elements}. Each term is at most~$d_t$.

\textit{Item~2} follows from Item~1 and Pinsker's inequality, and the bound by one follows from the definition of total variation.
\end{proof}

A uniform bound over histories is a sufficient condition, and not a replacement for estimates averaged over the target prefixes.

The constructive witnesses of the subsequent sections, that is, explicit constructions of instances with prescribed behavior, rely on which finite programs are realized by one instance without changing the parameters when the input changes. For this, a program is first written in an ideal form, on working states, and then transferred to the physical computation of the instance. The following definition separates these two levels.

\begin{definition}[Reference program and representation]
\label{ltint:p00:working-program}
A \emph{working state} of position~$i$ is a vector $u_i\in\mathbb R^D$ with $D$ coordinates. On a finite sequence of working states $u=(u_i)_i$, the norm
\[
 \|u\|_{\max}=\max_i\|u_i\|_\infty .
\]
is used. A \emph{reference operation} is a map of sequences of working states given by an explicit formula; reference operations need not be smooth. A \emph{reference program} is a finite sequence of reference operations. The \emph{physical computation} is the computation of an instance (Definition~\ref{ltint:p00:f01}) on its own states. For a program of $L$ operations, this computation is divided into $L$ steps (Definition~\ref{ltint:p00:boundary}), one for each operation, and the states of one position at all boundaries belong to one space. A \emph{representation} is a map from working states to states of the instance that has a left inverse on its image; this left inverse is called the \emph{inverse readout}.
\end{definition}

A compatible realization requires that the physical computation, after the inverse readout, reproduce the reference program with a given accuracy. Conditions C1 and C2 below specify the operations of the reference, and conditions C0, C3, and C4 are requirements of a compatible realization.

\begin{definition}[Component conditions]
\label{ltint:p00:src:a11:def:components}
Let $x_+=\max(x,0)$ be the positive part of a number. Consider a family of profiles in which the following reference operations admit a compatible realization. The representation $I_\delta$ has a left inverse map on its image; one and the same pair of maps is used throughout the program. In this definition, positions are numbered from zero.
\begin{enumerate}
 \item[(C0)] Initialization: the working state contains the indicators $t_{i,a}$ of the input token, including BOS, and the necessary finite number of zero coordinates. The start symbol stands only at position~$0$.
 \item[(C1)] Causal aggregation: adding to the selected coordinates the quantity
 \[
  \frac{1}{i+1}\sum_{j=0}^{i}V(u_j),
 \]
 where $V$ is the required affine map. The other coordinates are preserved.
 \item[(C2)] Local update: adding to the selected coordinates the quantity
 \[
  \sum_{j=1}^{r}c_j(h_j(u_i))_+,
 \]
 where $h_j$ are affine forms and $c_j$ are vector coefficients. The other coordinates are preserved.
 \item[(C3)] For each finite list of such operations, a common bounded cube of working states, and each $\delta>0$, there exist one compatible set of finite parameters and one representation $I_\delta$ in which all operations carry the states that represent the points of this cube into the image of the representation again and differ on them, after the inverse readout, from the reference by at most~$\delta$. The estimate is uniform over all positions and over all lengths not exceeding the context length of the instance, in the norm of the maximum over coordinates and positions; it includes the preserved coordinates. Initialization is exact. The context length of the instance is fixed in advance, together with the list of operations, the cube, and~$\delta$; the parameters and the representation may depend on it. In Lemma~\ref{ltint:p00:src:a11:lem:composition} of the appendix, a bounded initial error is allowed separately.
 \item[(C4)] For the same instance that satisfies C3, the selected output coordinates $u_y$ of the working state~$u$ of the position at which the output is taken are read out in the form
 \[
  z_y=\lambda(u)u_y+c(u)+r_y(u),
 \]
 where $\lambda(u)\ge\lambda_*>0$, $c(u)$ does not depend on $y$, and $|r_y(u)|\le e_{\rm read}<\lambda_*/4$ on the common cube. Condition C4 in this form is called \emph{weak}. For numerical interpolation, the \emph{strong condition~C4} is required: for any $\eta>0$, jointly with the local accuracy of C3, one can ensure $|z_y-u_y|\le\eta$.
\end{enumerate}
\end{definition}

Finite interpolation by transformers is studied, for example, in \cite{p00-madden2025next,p00-yu2025memorization,p00-kajitsuka2025optimal}; causal averages and the start token are treated in \cite{p00-yang2024counting,p00-yang2025cookbook}. What is essential here is a single working representation, a single instance, and preservation of the declared coordinates.

The following theorem asserts that any finite table of outputs can be written by a reference program and, under the component conditions, realized by one instance.

\begin{theorem}[Finite interpolation]
\label{ltint:p00:f16}
Let $P\subset\mathcal A^+$ be a finite set of nonempty words (without the service BOS), let $\mathcal O$ be a finite nonempty output alphabet, and let $v:P\to\mathbb R^{\mathcal O}$ be an arbitrary table. A word $w$ is processed as the text that consists of BOS followed by~$w$; the output working coordinates $u_y$ and the values $z_y$ read out from them are taken for the word~$w$ at the last position of this text.
\begin{enumerate}
 \item There exists one finite reference program of operations C1 and C2 that exactly writes $v(w)$ into the output working coordinates on each $w\in P$.
 \item Under conditions C0--C3 and the strong condition C4, one instance of the corresponding profile approximates the entire table of output scores with an arbitrarily given positive accuracy.
 \item Under the weak condition C4, every law $f:P\to\mathcal O$ is uniformly strictly realizable by one instance.
\end{enumerate}
Here a law $f$ is \emph{uniformly strictly realizable} if there is $\gamma>0$ such that on each word $w\in P$ the output score of the symbol $f(w)$ exceeds the score of any other output symbol by at least~$\gamma$.
\end{theorem}
The proof, including the separating code and the accumulation of error, is given in Appendix~\ref{ltint:p00:app:interpolation}. For a nonempty finite set of words, a context of length at least $1+\max_{w\in P}|w|$ suffices, taking BOS into account; for an empty table there are no restrictions.

\paragraph{A concrete realization profile.}\label{ltint:p00:realization-profile}
The component conditions hold in a profile close to common decoder transformers. Consider a profile with the following properties:
\begin{itemize}
 \item RMSNorm (Definition~\ref{ltint:p00:norms}) before attention, before the fully connected part, and before the output matrix, with a fixed $\varepsilon>0$; the last normalization and the output matrix together form the output readout;
 \item a SwiGLU fully connected part;
 \item residual connections;
 \item a full causal mask;
 \item a fixed RoPE only in queries and keys, without absolute positional features;
 \item an independent output readout, that is, an output matrix not tied to the input embeddings.
\end{itemize}
In this profile, the following conditions hold simultaneously.

\begin{theorem}[Realization bridge]
\label{ltint:p00:src:a11:thm:bridge}
Let a finite program of operations C1 and C2, an initialization, and selected output coordinates be given, as well as a fixed $\varepsilon>0$ and a fixed bounded cube of working states.
\begin{enumerate}
 \item There exists a profile of the indicated form in which, for every positive accuracy, there are one set of parameters and one compatible representation that ensure conditions C0--C3 and the strong condition C4 with this accuracy. The profile does not depend on the accuracy.
 \item The sizes of the profile are finite and do not depend on the current length.
 \item At each context length, the formula computation is jointly $C^1$ in the states and the continuous parameters.
 \item The profile is positionally homogeneous and admits a compatible extension.
\end{enumerate}
Here a profile is \emph{positionally homogeneous} if its local interfaces do not depend on the position number, except for the declared causal mask and the relative positional action, and a \emph{compatible extension} means a passage to larger lengths with prefix consistency (Definition~\ref{ltint:p00:prefix}).
\end{theorem}
The proof is given in Appendix~\ref{ltint:p00:app:realization}.

The exact value of an arbitrary real table is established for the reference program, while for the physical profile numerical approximation and strict selection are proved. The following are not asserted:
\begin{itemize}
 \item universal trainability;
 \item exact probability one for finite logits;
 \item realization by an arbitrary fixed profile;
 \item realization with a mandatory LayerNorm or with tied input and output readings;
 \item admissibility of all mixed interventions.
\end{itemize}
These questions are not included in the definition of the original evaluator.

\section{Mathematical Theory of Language: Semantic Patterns, Their Organization, and the Probabilistic Law}
\label{sec:p01}
In very different texts we recognize the same schemes for describing
events and constructing arguments.
We call such recurring schemes \emph{patterns}. One and the same
pattern may enter into the composition of many patterns of higher order.
In this way a hierarchy arises, at each level of which
new semantic relations may appear.

One and the same thought can be expressed in different ways. How can we establish
that two expressions are equivalent? To this end we find out what happens
if, in the subsequent argument, one of them is replaced by the other.
Do the same operations remain admissible? Do they lead to the same
results? If, for two contents of the same type, the answer to both
questions is positive in all the contexts under consideration, these
contents represent one \emph{semantic unit}.

The meaning of a whole depends both on the meaning of its parts and on how they
are connected with one another. To each rule for constructing a complex expression
from simpler ones we associate an operation on their meanings. We show
under which conditions this operation gives the meaning of the whole. This yields
the algebra of semantic units. The first of the two homomorphisms studied
in our work leads into it, and the transformer carries it out
(Chapters~\ref{c5:chapter} and~\ref{sec:ltint-homomorphism}).

Often it is only from the continuation of a text that we begin to understand how its beginning
should be interpreted. Of several possible interpretations, some
become more probable, others fall away. Moreover, the choice of an interpretation
of one fragment may substantially change our understanding of others.
To describe these dependencies, we construct the algebra of ensembles
of semantic patterns.

Let us now pose the converse question. To what extent does understanding the beginning
of a text help to predict its continuation? We learn to measure
the amount of additional information about possible continuations
that the recognition of one pattern provides when the others are already
known. This question is especially important
for understanding the training process of a transformer.
Indeed, it is precisely the prediction of the next token that we train it for.

Having described language and the transformer independently of each other, we can
proceed to compare them. The first step on this path~--- to find out
which properties of the internal representations of a transformer are preserved
under a change of the way they are written. The next chapter is devoted to this.

This section constructs the mathematical theory of language on which the subsequent sections rely. Language is considered from two sides: as an algebra of semantic patterns and as a probabilistic law on texts. The terms mentioned in this introductory text are defined in the subsections indicated by the references.

The boundary of the section is as follows. A statement is placed in this section if its formulation and proof speak only about language: about its algebra, its probabilistic law, contexts, and observations. Such statements contain no model parameters, model states, or reactions computed by a model. General lemmas on continuation laws are proved here for laws of language, and the subsequent sections apply them to laws of a model by reference. These are the stability of observation classes (Lemma~\ref{p01:t43}), late contrast (Lemma~\ref{p01:t42}), and identification by contexts (Subsection~\ref{p01:ident}). The section does not rely on any subsequent section.

The section consists of three parts. The first part constructs the algebra of language. Subsection~\ref{p01:generators} introduces the signature and the regular configurations. Subsection~\ref{p01:patterns} defines a pattern, its instances, and parameterized schemes. Subsection~\ref{p01:algebra} introduces the partial composition of patterns and establishes which part of a relational block suffices for its subsequent use. Subsection~\ref{p01:recursion} describes the hierarchy of formation of patterns, the term graph, and the order of occurrence. Subsection~\ref{p01:semantics} distinguishes expression, content, and denotation. Subsection~\ref{p01:equivalence} introduces contextual equivalence, and Subsection~\ref{p01:finite} introduces its finite criteria, the quotient structure of language, and the semantic unit. Subsection~\ref{p01:operations} defines the semantic operations.

The second part introduces the probabilistic law of language. Subsection~\ref{p01:law} defines the finite probabilistic language, the continuation laws, and partial observation. Subsection~\ref{p01:masses} constructs the mass algebra. Subsection~\ref{p01:ident} establishes identification by contexts and introduces the predictive factor. Subsection~\ref{p01:recognition} studies the recognition of an incomplete pattern. Subsection~\ref{p01:ladder} introduces the prefix probabilities and the hierarchy of nested semantic patterns. Subsection~\ref{p01:stability} proves the stability of observation classes, and Subsection~\ref{p01:demand} describes the new content of a composition and the conditional relevance of a pattern.

The third part (Subsections~\ref{p01:witness} and~\ref{p01:pwitness}) constructs witnesses: a bounded multilevel speech class and probabilistic laws on it and on other finite languages. The witnesses show that the requirements of the general model are jointly satisfiable and serve as concrete objects of study, but they do not restrict the general model of language. Long proofs are moved to Appendix~\ref{app:p01}.

\medskip\noindent\textbf{Part I. The algebra of language.} The first part defines language as a many-sorted partial algebra of configurations with observations. It defines patterns and their composition, the hierarchy of formation, the content of expressions, and the contextual congruence, which identifies objects indistinguishable by the declared observations.

\subsection{Generators, Bonds, and Regular Configurations}
\label{p01:generators}
This subsection introduces the vocabulary on which the algebra of language is built. First the signature is given: the types of objects, the generators, and the constructors (Definition~\ref{p01:signature}). Then the regular configurations of which the carriers consist are defined (Definition~\ref{p01:d01}).

The theory of patterns of Grenander rests on generators, the places where they are bound, and the regularity conditions of configurations \cite{grenander1997,grenander2007}. Linguistic objects are of different types: names, relations, propositions, descriptions of laws. Not every operation applies to every tuple of arguments: for example, two propositions are concatenated into a path only if the second begins with the name with which the first ends. Therefore, to describe linguistic structures we use a many-sorted partial algebra. In it each object has a type, and each operation is defined only on the declared admissible tuples of arguments (cf.\ \cite[Sect.~3]{kracht2006}).

\begin{definition}[Signature and constructors]\label{p01:signature}
The \emph{signature} of an algebra of language specifies:
\begin{itemize}
\item a set of \emph{types}~$Q$;
\item for each type $q\in Q$, a set of \emph{elementary generators}~$G_q$ of this type;
\item the types of bonds and the places where generators are bound;
\item a family of \emph{constructors}~$F$.
\end{itemize}
Each type $q$ is assigned a \emph{carrier}~$C_q$~--- the set of admissible configurations of type~$q$; which configurations are admissible is specified by Definition~\ref{p01:d01}. For each constructor a partial function is given:
\[
 f:C_{q_1}\times\cdots\times C_{q_m}\rightharpoonup C_q .
\]
Here
\begin{itemize}
\item $(q_1,\ldots,q_m)$~--- the finite list of argument types;
\item $q$~--- the result type;
\item $\operatorname{Dom}(f)$~--- the set of admissible argument tuples, that is, the domain of definition of~$f$.
\end{itemize}
\end{definition}
Nullary constructors belong to the elementary generators.

Generators and constructors specify what linguistic objects are built from. The object itself is a configuration: a set of uses of generators connected with one another. The following definition names the parts of a configuration and the conditions of its admissibility.

\begin{definition}[Regular configuration]\label{p01:d01}
A \emph{regular configuration} can be specified by:
\begin{itemize}
\item a finite set of \emph{occurrences}, that is, separate uses of generators;
\item labels of the occurrences;
\item named \emph{roles}, that is, names of the places that the occurrences take in the configuration;
\item typed relations on the occurrences;
\item external binding places with parameters.
\end{itemize}
The set of external binding places together with their parameters is called the \emph{external interface} of the configuration. Bonds may have arity greater than two. \emph{Local regularity} determines the admissibility of individual bonds. \emph{Global regularity} determines the admissibility of the configuration as a whole, including the consistency of shared parameters. The carrier $C_q$ contains only regular configurations. On its domain of definition a constructor returns a regular configuration with a declared external interface.
\end{definition}
An object, its occurrence, its type, and its referent are distinguished: two occurrences of a name may point to one object. Configurations can be identified up to renaming of internal identifiers that preserves roles, labels, and bonds. Then the constructors are required to be well defined on the classes. One can also work with the finite structures themselves, without factorization.

The general model does not require finiteness of carriers, binarity, totality, associativity, or tree structure. Global regularity is not derived from local regularity without an additional condition.

\begin{example}
Let the types be a name, a relation name, and a proposition. The generators of the name type are the names of objects $A$, $B$, $C$, and the generator of the relation-name type is the name~$E$ of the relation ``immediately precedes''. The proposition ``$A$ immediately precedes $B$'' is specified by a configuration of three occurrences: the names $A$ and~$B$ take the roles of the first and the second argument, and the name~$E$ takes the role of the relation. A constructor that builds, from two propositions on immediate precedence, a proposition on precedence through one object is partial. It is defined on the pair ``$A$ immediately precedes $B$'', ``$B$ immediately precedes $C$'' and is not defined on a pair in which the second name of the first proposition differs from the first name of the second. Its domain of definition consists of the pairs with a coinciding middle name.
\end{example}

\subsection{Pattern, Its Invariants, and Instances}
\label{p01:patterns}
This subsection separates the scheme of a regularity from the set of its concrete instances. First a pattern and its instances are defined (Definition~\ref{p01:d02}), together with the invariance of a pattern under a group of transformations (Definition~\ref{p01:invariant}). Then a parameterized scheme with a substitution graph is introduced (Definition~\ref{p01:d11}), the rule of joint substitution is proved (Lemma~\ref{p01:t14}), and schemes over composite objects are described (Remark~\ref{p01:sch}).

The passage from a concrete configuration to a regularity requires separating the scheme from the set of its instances. In language a pattern is a recurring scheme: for example, the scheme ``$x$ immediately precedes $y$'' with variables $x$ and~$y$, whose instances are all propositions of this form. Invariant families of configurations are considered by Grenander \cite[Sect.~2.3]{grenander2007}; below, a transformation group is an additional structure rather than a mandatory part of every pattern.

\begin{definition}[Pattern]\label{p01:d02}
A \emph{scheme} of type $q$ is specified in one of two ways.
\begin{enumerate}
\item A \emph{constructive scheme} contains:
\begin{itemize}
\item $e$~--- a finite expression over generators, typed variables, and constructors;
\item $H_P$~--- a predicate of admissible joint substitutions.
\end{itemize}
Its \emph{instances} are the values of $e$ under substitutions from $H_P$ for which all constructors used are defined. One variable has one value in all its occurrences.
\item A scheme can also be specified by a \emph{structural predicate} on $C_q$; its instances are the configurations that satisfy the predicate.
\end{enumerate}
The set of instances of a scheme $P$ is denoted by $\operatorname{Inst}(P)$. A scheme is \emph{realizable} if this set is nonempty. A \emph{pattern} of type~$q$ is a regular scheme~$P$ with a nonempty set of instances
\[
 \operatorname{Inst}(P)\subseteq C_q .
\]
Regularity of a scheme means that its instances lie in the carrier $C_q$ of regular configurations (Definition~\ref{p01:d01}).
\end{definition}
Different schemes may have the same sets of instances. The sets of instances of different patterns may intersect. An empty set of instances is not a realizable pattern.

Nonemptiness by itself does not ensure that a scheme is meaningful. In language a pattern is a recurring scheme whose recurrence is measured by the probability mass of its instances (Subsection~\ref{p01:ladder}) rather than by the number of distinct values of the scheme.

\begin{example}
Let the expression $e$ be composed of two atoms ``$x$ immediately precedes $y$'' and ``$y$ immediately precedes $z$'' with name variables $x,y,z$, and let the predicate $H_P$ admit any names. The instances of this constructive scheme are all pairs of propositions ``$u$ immediately precedes $v$'', ``$v$ immediately precedes $w$''. The variable $y$ takes one value in all its occurrences, so the second proposition begins with the name with which the first ends.
\end{example}

Many regularities of language do not depend on specific names: the scheme is preserved under a consistent renaming. This is expressed by the action of a group of transformations on the carriers.

\begin{definition}[Invariance of a pattern]\label{p01:invariant}
Let a group $H$ act on the carriers preserving types. The set of instances of a pattern $P$ is called \emph{invariant} under $H$ if
\[
 h\operatorname{Inst}(P)=\operatorname{Inst}(P)\qquad(h\in H).
\]
Here $h\operatorname{Inst}(P)$~--- the image of the set of instances under the action of the transformation~$h$.
\end{definition}
A special case is the orbit of a configuration; an invariant set may consist of several orbits.

\begin{example}
The scheme of two atoms $E(a,b)$ and $E(b,c)$ with a shared variable $b$ is preserved under a consistent renaming of names. Fixing the name $a$ restricts the group of transformations preserving the scheme.
\end{example}

Preservation of the scheme does not mean preservation of the content of a statement in a fixed world. Under a transformation, the external parameters must be preserved, or their transformation must be specified explicitly.

The set of instances does not remember at which value of the parameters each instance was obtained. This dependence is preserved by the substitution graph; it is needed for joint substitution and for the composition of schemes.

\begin{definition}[Parameterized scheme]\label{p01:d11}
Let $X$ be a finite set of typed variables. A \emph{parameterized scheme} is a pair $P=(e,H)$, where $e$ is an expression and $H\subseteq\operatorname{Val}(X)$ is the set of admissible assignments. The \emph{graph} of the scheme is the set
\[
 G(P)=\{(u,s):u\in H,\ e(u)\text{ is defined and equals }s\}.
\]
Here
\begin{itemize}
\item $\operatorname{Val}(X)$~--- the product of the carriers of the variables from $X$, that is, the set of assignments; for $X=\varnothing$ this is the one-element set of empty assignments;
\item $u$~--- an assignment of the parameters from $X$;
\item $s\in C_q$~--- the result of the expression.
\end{itemize}
The set $\operatorname{Inst}(P)$ is the projection of $G(P)$ onto the result. Empty intermediate graphs are admissible but do not define a realizable pattern.
\end{definition}
The graph preserves the dependence of the result on the parameters, which may disappear under projection.

\begin{example}
Let $X$ consist of one variable $x$ with the carrier $\{0,1\}$, and let all assignments be admissible. The expressions $x$ and $1-x$ on $\{0,1\}$ have the same set of values $\{0,1\}$ but different graphs: the first sends $x=0$ to $0$, and the second sends it to $1$.
\end{example}

A substitution of expressions for the parameters of a scheme must check all constraints on one assignment. The following lemma describes where such a substitution is defined.

\begin{lemma}[Joint substitution into a scheme]\label{p01:t14}
Let $P=(e,H)$ be a parameterized scheme over $X$, and let each $x\in X$ be assigned a typed expression $t_x$ over a common set of variables $Y$ with a constraint $H_x$. For $v\in\operatorname{Val}(Y)$ at which all $t_x(v)$ are defined, put
\[
 u=(t_x(v))_{x\in X}.
\]
\begin{enumerate}
\item The substitution of the expressions $t_x$ into $P$ is defined exactly for those $v\in\operatorname{Val}(Y)$ for which all conditions $H_x$ hold, all $t_x(v)$ are defined, the assignment $u$ belongs to $H$, and $e(u)$ is defined.
\item When it is defined, the result of the substitution equals $e(u)$.
\end{enumerate}
The conditions of item~1 apply to all declared parameters, including those not used in $e$.
\end{lemma}
\begin{proof}
Suppose that all $t_x(v)$ are defined. The substitution lemma for many-sorted partial terms (Remark~2.38, Definition~2.34 in \cite{climent2026}) gives two facts: the substituted expression is defined at $v$ if and only if $e$ is defined at $u=(t_x(v))_{x\in X}$, and when they are defined their values are equal. The second fact is item~2.

For item~1 our scheme additionally requires $v\in H_x$ for all $x$ and $u\in H$. All constraints are checked on a single assignment; definedness is required for all declared parameters, even those not occurring in $e$. Therefore the graph of the composite scheme has exactly the stated domain, and for a nonempty graph the scheme is realizable by Definition~\ref{p01:d11}.
\end{proof}

\begin{remark}[Schemes over composite objects]\label{p01:sch}
For the descriptions themselves one can introduce a separate type $\operatorname{Sch}(X,q)$ with fixed types of parameters and result. The application operation $\operatorname{app}(P,u)$ is defined when $u\in H$ and $e(u)$ is defined, and returns $e(u)$. The variables of a scheme may range over carriers of composite types, in particular over sets of values of other schemes and over the type $\operatorname{Sch}(X',q')$ itself. Such a scheme remains a parameterized scheme in the sense of Definition~\ref{p01:d11} over the corresponding types, and Lemma~\ref{p01:t14} applies to it. Constructors whose operands are schemes or their sets of instances are specified separately on these types and obey Definition~\ref{p01:d01}.

Arbitrary self-applicability, finiteness of all schemes, or their expressibility in each particular language are not assumed here. The order of a pattern is understood below as the order of its formation (Definition~\ref{p01:d13}), not as the level of a type in this construction.
\end{remark}

\subsection{Algebra of Operations on Patterns}
\label{p01:algebra}
The composition of patterns must preserve not only the admissibility of the individual arguments but also the constraints on their joint use. This subsection introduces the partial composition of patterns (Definition~\ref{p01:d03}), specialization (Definition~\ref{p01:spec}), and the composition of schemes with shared variables (Lemma~\ref{p01:t02}). Then the relational block and its interface are defined (Definition~\ref{p01:relblock}), and it is established which part of a block suffices for its subsequent use (Theorems~\ref{p01:t15} and~\ref{p01:t16}). This result is transferred to sums of products over a commutative semiring (Theorem~\ref{p01:t26} and Corollary~\ref{p01:t27}); the nonnegative case of the latter yields the block masses of the probabilistic law in Subsection~\ref{p01:masses}.

A constructor is applied to the instances of several patterns, but not to every tuple of them. Some combinations are forbidden by a joint constraint, for example by the requirement that one and the same name occupy the same role in two arguments.

\begin{definition}[Partial composition of patterns]\label{p01:d03}
Let $f$ be a constructor with input types $(q_1,\ldots,q_m)$, let $P_1,\ldots,P_m$ be patterns of these types, and let $A_i=\operatorname{Inst}(P_i)$. Let $R\subseteq\prod_i C_{q_i}$ be a \emph{joint constraint}; if there is no separate constraint, $R$ is the whole product. Put
\begin{align*}
 D&=R\cap\operatorname{Dom}(f)\cap\prod_i A_i,\\
 B&=f[D].
\end{align*}
Here
\begin{itemize}
\item $A_i$~--- the set of instances of the $i$-th argument;
\item $D$~--- the set of jointly admissible tuples;
\item $B$~--- the set of instances of the result.
\end{itemize}
The \emph{composition} of realizable patterns $P_1,\ldots,P_m$ by the constructor $f$ under the constraint $R$ is defined when $D\ne\varnothing$.
\end{definition}
The scheme of the result uses a joint set of variables and the expression $f$ over the schemes of the arguments. For structural predicates, membership in $B$ is determined by the existence of a tuple from $D$. If $R$ depends on the roles of the scheme, these roles remain part of the object. Transformations of parameters must preserve regularity on their domain of definition.

\begin{example}
Even nonempty sets $A_i$ do not guarantee that $D$ is nonempty. Let a constructor join two propositions, and let the joint constraint $R$ require that the same name occupy the common role in both arguments. If the first scheme fixes the name $A$ in this role and the second fixes a different name $B$, then both sets of instances are nonempty, while $D$ is empty and the composition is not defined.
\end{example}

A regularity can be narrowed by fixing some of its parameters and generalized by passing to a more general scheme.

\begin{definition}[Specialization and abstraction]\label{p01:spec}
A \emph{specialization} of a scheme is a scheme obtained by fixing the value of one of its variables. \emph{Abstraction} is a passage from a scheme or a configuration to an explicitly given more general scheme or class.
\end{definition}
The nonempty set of instances of a specialization is contained in the original one. Abstraction does not mean a single algorithm for finding a regularity.

For schemes given by expressions, the joint constraint is generated by the shared variables.

\begin{lemma}[Joint composition of schemes]\label{p01:t02}
Let the arguments of a constructor $f$ be represented by expressions $e_i$, $i=1,\ldots,m$, and let $D_{\mathrm{joint}}$ be the set of tuples of argument values obtained by a single admissible common substitution and belonging to $\operatorname{Dom}(f)$.
\begin{enumerate}
\item The set of values of $f(e_1,\ldots,e_m)$ equals $f[D_{\mathrm{joint}}]$.
\item If the variables are independent and the joint constraint depends only on the values of the arguments, then $D_{\mathrm{joint}}=D$ from Definition~\ref{p01:d03}.
\end{enumerate}
\end{lemma}
\begin{proof}
\textit{Item~1.} The evaluation of a composite expression uses the values of the arguments under a single substitution; conversely, every tuple from $D_{\mathrm{joint}}$ has such a substitution.

\textit{Item~2.} For independent variables, separate substitutions can be combined and $R$ can be checked on their values. For shared variables there is no such combination without a check of consistency.
\end{proof}
The binding of shared roles is essential also in compositional relational semantics \cite[Sect.~2.4]{liang2013}.

A composite content is often specified by a set of relations on shared variables. Each relation constrains its own variables, and the shared variables bind the relations to one another. To use such a set further, it is convenient to store not the whole joint relation but only its part on the variables needed from outside. The following definition introduces these notions.

\begin{definition}[Relational block, joint relation, and interface]\label{p01:relblock}
Let $R_j\subseteq\operatorname{Val}(V_j)$ be a finite family of relations on finite sets of typed variables $V_j$; each relation $R_j$ is called a \emph{relational block}. Denote
\begin{align*}
 V&=\bigcup_j V_j,\\
 J&=\{v\in\operatorname{Val}(V):\forall j,\ v|_{V_j}\in R_j\},\\
 I_j&=(V_j\cap O)\cup(V_j\cap\bigcup_{k\ne j}V_k),\\
 V'&=\bigcup_j I_j .
\end{align*}
Here
\begin{itemize}
\item $V$~--- all variables of the blocks;
\item $O\subseteq V$~--- the required output variables;
\item $v|_{V_j}$~--- the restriction of the assignment $v$ to the variables $V_j$;
\item $J$~--- the \emph{joint relation}, or the join of the blocks;
\item $I_j$~--- the \emph{retained interface} of block $j$: its output variables and the variables shared with other blocks;
\item $V'$~--- the variables of all interfaces;
\item $\pi_I$~--- the projection onto the variables $I$.
\end{itemize}
An \emph{external relational context} of a block with interface $I$ is a family of relations that meets the block only in the variables $I$ and observes the external outputs or the nonemptiness of the join, but not the hidden variables of the block. A \emph{test} $I=u$ is such a context consisting of one one-element relation $\{u\}$ on the variables $I$.
\end{definition}

\begin{theorem}[Exact projection of a relational block]\label{p01:t15}
In the notation of Definition~\ref{p01:relblock},
\[
 \pi_O(J)=\pi_O\{u\in\operatorname{Val}(V'):
                  \forall j,\ u|_{I_j}\in\pi_{I_j}(R_j)\}.
\]
\end{theorem}
\begin{proof}
The restriction of $v\in J$ to $V'$ satisfies the right-hand side. Conversely, for each $j$ there exists a witness $v_j\in R_j$ that agrees with $u$ on $I_j$. Any variable shared by two blocks lies in both interfaces, so the witnesses agree on the intersections. Gluing them, we obtain $v\in J$ that agrees with $u$ on $V'$. Since $O\subseteq V'$, the outputs coincide.
\end{proof}
Empty relations and interfaces are admissible. No tree structure or acyclicity of the bonds is required. Additional joint constraints are accounted for as separate relations or inside the blocks.

This is an application of the usual joins and projections to the problem of preserving semantic roles; cf.\ the relational representation of conjunctive queries of Chandra and Merlin \cite[Sect.~3]{chandra1977}. Elimination of a variable while preserving the joint constraint on the remaining variables is a known technique for solving constraint systems: the adaptive consistency procedure \cite[pp.~18--19, Theorem~2.12]{dechter1987}, variable elimination by blocks \cite[Sect.~2.1, Fig.~3, Theorem~1]{dechter1999}, and \cite[Sect.~4.5]{poole2023}. Here a version is proved for arbitrary carriers and for all required output variables, without transferring estimates of computational complexity.

Theorem~\ref{p01:t15} implies that a block can be replaced by its projection onto the interface without changing anything that is visible from outside.

\begin{theorem}[Sufficiency of the interface and repeated encapsulation]\label{p01:t16}
Let $R$ and $R'$ be relational blocks, and let $I$ be a fixed set of their variables.
\begin{enumerate}
\item The equality $\pi_I(R)=\pi_I(R')$ suffices for indistinguishability of the blocks in external relational contexts with interface $I$.
\item If all tests $I=u$ are available, this equality is also necessary.
\item Let a \emph{grouping} unite several blocks of a system into one. In any finite sequence of groupings, replacing a block by the projection of its internal join preserves the resulting relation, provided that all variables shared with the rest of the system and the required outputs are preserved.
\end{enumerate}
\end{theorem}
\begin{proof}
\textit{Item~1} follows from Theorem~\ref{p01:t15}.

\textit{Item~2.} For distinct projections, choose $u$ from their symmetric difference. The join with the one-element relation $\{u\}$ is nonempty for exactly one of the blocks.

\textit{Item~3.} Repeated grouping preserves the result by induction on the number of replacements, applying Theorem~\ref{p01:t15} at each step.
\end{proof}
Repeated encapsulation uses the known principle of successive elimination of variables \cite[Sect.~2.1]{dechter1999}. The necessity condition in item~2 refers to the declared class of external tests.

\begin{example}
The relations $\{(a,b_1)\}$ and $\{(b_2,c)\}$ with $b_1\ne b_2$ do not join over the shared variable. Its premature removal creates a spurious pair $(a,c)$. Similarly, the two constraints $g=2$ and $g=3$, after independent removal of $g$, become two nonempty nullary relations although there is no joint solution.
\end{example}

Therefore shared referents, the world $W$ (Definition~\ref{p01:d07}), and the law parameter $g$ must be preserved until the last constraint that uses them. For a fixed world, the result is applied pointwise; otherwise the world enters the interface. A projection does not automatically preserve the origin and all internal bonds, and an arbitrary partial algebra need not be relational.

Theorems~\ref{p01:t15} and~\ref{p01:t16} use only the fact that existence distributes over a conjunction of conditions on disjoint variables. The same computation holds for sums of products in any commutative semiring: instead of the existence of a solution, weights are summed, and instead of the conjunction of conditions, factors are multiplied. In the probabilistic law of language this computation yields the block masses.

\begin{theorem}[Variable elimination over a commutative semiring]\label{p01:t26}
Let $(\mathbb K,\oplus,\otimes,0,1)$ be a commutative semiring, let $V_j$, $V$, and $O$ be as in Definition~\ref{p01:relblock}, let the carriers of all variables be finite, and let the interfaces $I_j\subseteq V_j$ satisfy the inclusion
\[
 I_j\supseteq(V_j\cap O)\cup\Bigl(V_j\cap\bigcup_{k\ne j}V_k\Bigr),\qquad V'=\bigcup_j I_j .
\]
Let each block be assigned a factor $\psi_j:\operatorname{Val}(V_j)\to\mathbb K$ with the marginal
\[
 \hat\psi_j(i)=\bigoplus_{\substack{w\in\operatorname{Val}(V_j)\\ w|_{I_j}=i}}\psi_j(w),\qquad i\in\operatorname{Val}(I_j).
\]
Here $\psi_j$ is the \emph{factor} of block $j$, that is, a function of the assignments of its variables with values in the semiring, and $\hat\psi_j$ is the \emph{marginal} of the factor on the interface $I_j$. Then for each $o\in\operatorname{Val}(O)$
\[
 \bigoplus_{\substack{v\in\operatorname{Val}(V)\\ v|_O=o}}\ \bigotimes_j\psi_j(v|_{V_j})
 =\bigoplus_{\substack{u\in\operatorname{Val}(V')\\ u|_O=o}}\ \bigotimes_j\hat\psi_j(u|_{I_j}).
\]
\end{theorem}
\begin{proof}
A variable from $V\setminus V'$ occurs in exactly one set $V_j$: if it occurred in two, it would lie in the interfaces of both. Moreover, $V_j\cap V'=I_j$: a variable from $V_j\cap I_k$ with $k\ne j$ is shared by $V_j$ and $V_k$ and therefore lies in $I_j$. Consequently, $V$ is partitioned into $V'$ and the pairwise disjoint parts $V_j\setminus I_j$, and each $v\in\operatorname{Val}(V)$ is uniquely written as a tuple $(u,w_1,w_2,\ldots)$ with $u\in\operatorname{Val}(V')$, $w_j\in\operatorname{Val}(V_j\setminus I_j)$, and $v|_{V_j}=(u|_{I_j},w_j)$. Since $O\subseteq V'$, the condition $v|_O=o$ concerns only $u$. The sum over $v$ splits into a sum over $u$ and sums over $w_j$; by distributivity and commutativity, the sum over $w_j$ enters the $j$-th factor and yields $\hat\psi_j(u|_{I_j})$.
\end{proof}
The Boolean semiring $(\{0,1\},\vee,\wedge)$ with factors equal to the indicators of the relations $R_j$ gives Theorem~\ref{p01:t15} on finite carriers; for arbitrary carriers it is proved above directly. The semiring $(\mathbb R_{\ge0},+,\times)$ gives the block masses of the probabilistic law (Theorem~\ref{p01:t29}).

This is the generalized distributive law for sums of products, known in the theory of message-passing algorithms \cite[Sect.~II, formulas~(2.1)--(2.2)]{p01-aji2000}, \cite[Sect.~II, formulas~(1), (3), (4)]{p01-kschischang2001}; novelty is not claimed. The value of the formulation is that the relational and the probabilistic cases are one theorem.

The marginal of a block is not only sufficient for the computation but also necessary if the external factors can be chosen freely.

\begin{corollary}[Sufficiency and necessity of the block marginal]\label{p01:t27}
Suppose that under the conditions of Theorem~\ref{p01:t26} the factor $\psi_j$ is replaced by a factor $\psi'_j$ on the same variables $V_j$ with the same interface $I_j$.
\begin{enumerate}
\item If $\hat\psi'_j=\hat\psi_j$, then both sides of the equality of Theorem~\ref{p01:t26} do not change for any remaining factors that meet block $j$ only in $I_j$.
\item If the full sums, that is, the sums over all assignments of the variables of the system, coincide for all systems of the remaining factors on arbitrary finite sets of variables that meet $V_j$ only in $I_j$, then $\hat\psi'_j=\hat\psi_j$.
\end{enumerate}
\end{corollary}
\begin{proof}
\textit{Item~1} follows from the right-hand side of the equality of Theorem~\ref{p01:t26}, which depends on block $j$ only through $\hat\psi_j$.

\textit{Item~2.} Take an external factor $\varepsilon_i$ on the variables $I_j$ equal to $1$ at the point $i$ and $0$ at the other points. If the system contains additional external variables, we fix each of them by a pointwise factor; the remaining factors are chosen equal to one. For a fixed set of output variables $O$, sum the equal observable sums over all its values. In the full sum there remain exactly the assignments of block $j$ for which $w|_{I_j}=i$. Therefore we obtain $\hat\psi_j(i)$ and $\hat\psi'_j(i)$, respectively. Their coincidence for each $i$ gives the equality of the marginals.
\end{proof}
If only normalized sums are observed, such as probabilities in a single external context, the overall scale of the block is not observable. Theorem~\ref{p01:t33} establishes when it becomes observable.

\begin{remark}[A shared variable on the interface]\label{p01:overlap}
The requirement to preserve shared variables on the interface is essential also when the factors of the blocks are preserved instead of the blocks themselves. Let the signs $x_1,x_2,x_3\in\{\pm1\}$ be independent, and let the observed response be $O(x_1,x_2,x_3)=x_1x_2x_3$. For the blocks on the variables $\{x_1,x_2\}$ and $\{x_2,x_3\}$ the local factors are $x_1x_2$ and $x_2x_3$. The tuples $(+,+,+)$ and $(-,-,-)$ have equal local factors but opposite values of the response. If, however, the shared variable $x_2$ is preserved on the interface of both blocks, the response is recovered:
\[
 x_1x_2x_3=(x_1x_2)\,(x_2x_3)\,x_2 .
\]
\end{remark}

\subsection{Recursive Formation of Patterns and the Term Graph}
\label{p01:recursion}
\label{p01:hierarchy}
This subsection describes how patterns are formed from one another. First the generated hierarchy of configurations is introduced (Definition~\ref{p01:d04}) and its closure is proved (Theorem~\ref{p01:t03}). Then the term graph and the history of formation are introduced (Definition~\ref{p01:d06}), followed by the rank of a node of the graph (Lemma~\ref{p01:t05}), the order of an occurrence, and the superimposed family of occurrences over a single string (Definition~\ref{p01:d13}).

A composite configuration can become an argument of the next operation if its type and interface satisfy the domain of definition of the constructor. Thus propositions are built from names, and conjunctions and arguments are built from propositions. The idea of encapsulating configurations into generators is present in Grenander \cite[Sect.~4.11, 5.5]{grenander2007}; in contrast to the special case of closed bonds, we explicitly preserve the necessary external roles. The construction of a generated subalgebra by successive application of finitary operations is known not only for total algebras \cite[Ch.~II, Theorem~3.2]{burris1981} but also for partial ones \cite[Sect.~1.2, Proposition~1.4]{burmeister1993}. Below this principle is applied to a typed hierarchy of configurations.

\begin{definition}[Generated hierarchy]\label{p01:d04}
Let $A_{q,0}\subseteq C_q$ be the \emph{elementary configurations} of type $q$, including the results of nullary constructors. Define recursively
\begin{align*}
 A_{q,k+1}&=A_{q,k}\cup
 \bigcup_{f:\,\operatorname{out}(f)=q}
 \{f(a): a\in\operatorname{Dom}(f),\ a_i\in A_{q_i,k}\},\\
 A_{q,*}&=\bigcup_{k\ge0} A_{q,k}.
\end{align*}
Here
\begin{itemize}
\item $k$~--- the number of the formation step;
\item $\operatorname{out}(f)$~--- the output type of the constructor $f$;
\item $a$~--- a tuple of arguments, and $a_i$ is its $i$-th component of type $q_i$;
\item $A_{q,k}$~--- the configurations of type $q$ formed in at most $k$ steps;
\item $A_{q,*}$~--- all formable configurations of type $q$.
\end{itemize}
The families over all types are denoted by $A_0=(A_{q,0})_{q\in Q}$ and $A_*=(A_{q,*})_{q\in Q}$. Being elementary is relative to the chosen initial family.
\end{definition}

\begin{example}
Let the elementary configurations be the names $A$, $B$, $C$ and the relation name~$E$, and let the constructors be the construction of a proposition from two names and a relation name and the partial concatenation of two propositions with a coinciding middle name from the example after Definition~\ref{p01:d01}. Then there are no elementary propositions, the propositions on immediate precedence appear at the first step, and the propositions on precedence through one object appear at the second.
\end{example}

\begin{theorem}[Closure and structural induction]\label{p01:t03}
\begin{enumerate}
\item The family $A_*$ is the smallest family that contains $A_0$ and is closed under all declared partial constructors on their domains of definition.
\item A property that holds on $A_0$ and is preserved by every admissible constructor holds on $A_*$.
\end{enumerate}
\end{theorem}
\begin{proof}
\textit{Item~1.} Take the disjoint union of the carriers $C_q$. The label of each element indicates its type. Each constructor defines a partial operation on this union: its domain contains only tuples of the declared input types, and the result has the declared output type. Such a passage to a single-sorted partial algebra is described in \cite[appendix, Theorem~3.6]{burmeister1993}. At each step, the union of the labeled sets $A_{q,k}$ coincides with the result of $k$ successive applications of the generation operator from Proposition~1.4 of the same work: the initial set, including the defined nullary results, and the rule for adding values on the domain of definition coincide. By Proposition~1.4(ii), the union over all steps is the generated closed set. Its intersections with the individual carriers give exactly the family $A_*$.

\textit{Item~2} is given by the structural induction from Sect.~1.2 of \cite{burmeister1993}.
\end{proof}
Finiteness of $A_*$ does not follow without an additional restriction. Even on a finite carrier the number of syntactic descriptions may be infinite, although the number of extensional families is finite.

The recursion defines a term graph, which should be distinguished from the network of substantive relations between objects. The term graph records which values entered each subsequent value and in which roles.

\begin{definition}[Term graph]\label{p01:d06}
A \emph{finite term graph} is a finite directed acyclic graph of occurrences $V$. An edge $u\to v$ means the use of the value $u$ as an immediate constituent of $v$. A nonelementary node has a finite tuple of predecessors with labeled roles, a constructor of the required type, and its defined result. \emph{Elementary nodes} are the nodes without predecessors; they have values from $A_0$. A \emph{root} is a node whose value is not used as a constituent of another node. A term graph with a distinguished root is called the \emph{history of formation} of the value of this root, or briefly the \emph{history}.
\end{definition}
One node may be used in several roles and by several parents; there may be several roots. A similar organization of many-sorted term graphs with shared subterms is considered in the theory of term hypergraphs \cite[Definitions~3.1--3.2]{hoffmann1991} and \cite[Sect.~1.3.3]{plump1999}. Here, in addition, the values of the partial constructors and the semantic roles are fixed.

Substantive connections may be cyclic and may link different levels without being edges of formation. One configuration may have several histories.

\begin{example}
The proposition on the precedence of $A$ before $C$ through $B$ from the previous example has a history with the elementary nodes $A$, $B$, $C$, $E$, two nodes of propositions ``$A$ immediately precedes $B$'' and ``$B$ immediately precedes $C$'', and the root, which is their concatenation. The node $B$ is used by two parents: in the second role of the first proposition and in the first role of the second. The node $E$ is also shared by both propositions.
\end{example}

The rank of a node measures how many successive applications of constructors were needed to form it.

\begin{lemma}[Order and rank of a graph]\label{p01:t05}
Let $V$ be a finite acyclic graph, and let $u\prec v$ mean the existence of a nonempty directed path from $u$ to $v$.
\begin{enumerate}
\item The relation $\prec$ is a strict partial order.
\item There exists a unique function $d:V\to\mathbb N$ satisfying
\[
 d(v)=
 \begin{cases}
 0,&\text{if }v\text{ has no predecessors},\\
 1+\max_{u\to v} d(u),&\text{otherwise}.
 \end{cases}
\]
\item The value $d(v)$ equals the maximal length of a path ending at $v$.
\item From $u\prec v$ it follows that $d(u)<d(v)$.
\end{enumerate}
The function $d$ is called the \emph{rank}.
\end{lemma}
\begin{proof}
\textit{Item~1.} Transitivity follows from the concatenation of paths, irreflexivity from acyclicity.

\textit{Item~2.} In a nonempty finite acyclic graph there is a node without predecessors, since otherwise successive passage to a predecessor would lead to a cycle. Successive removal of such nodes defines a topological order. The recursion in it defines $d$ uniquely. For the empty graph the function is empty.

\textit{Item~3.} The maximal path length satisfies the same recursion, since the last step of a nonempty path is an edge $u\to v$.

\textit{Item~4.} Along an edge the rank strictly increases, hence it increases along a path.
\end{proof}
In the history from the previous example the elementary nodes have rank $0$, the two propositions have rank $1$, and the root has rank $2$.

A term graph can be unfolded into a finite tree of constructors by copying the shared preceding nodes in decreasing order of rank. The values are preserved by the functionality of the operations. The unfolding of a term graph into a term and the distinction between representations with shared and copied subterms belong to the known apparatus of term graphs \cite[Sect.~1.3]{plump1999}. In this, the preservation of the identity of occurrences and of all shared roles is not guaranteed.

The rank of a graph is not necessarily equal to the minimal step at which a value appears in $A_*$ and is not an invariant rank of meaning. Different expressions of one content may have different depths. The recursive repetition of the composition principle formalizes multilevel structure but does not establish geometric self-similarity, a scaling law, or a fractal dimension of speech. Words, groups of words, utterances, and descriptions of laws need not form a single strict partition.

The order of a pattern in the subsequent sections is understood through the rank of a history, and one string, as a rule, carries several histories at once. We introduce two notions for this purpose.

\begin{definition}[Order of an occurrence and superimposed family of occurrences]\label{p01:d13}
Let a term graph $V$ with the rank $d$ from Lemma~\ref{p01:t05} be given. The \emph{order} of an occurrence $v\in V$ in this graph is the number $d(v)$.

Let $x=x_1\cdots x_n$ be a string over an alphabet $\Sigma$, and let $[n]=\{1,\ldots,n\}$ be the set of its positions. A \emph{superimposed family of pattern occurrences} in the string $x$ is a finite family
\[
 (p_i,J_i,V_i)_{i\in I},
\]
where
\begin{itemize}
\item $p_i$~--- a pattern (Definition~\ref{p01:d02}) of which the occurrence $i$ is an instance;
\item $J_i\subseteq[n]$~--- the \emph{carrier} of the occurrence, not necessarily contiguous;
\item $V_i$~--- the term graph of the occurrence (Definition~\ref{p01:d06}), whose root gives its instance, that is, the history of the occurrence.
\end{itemize}
The carriers and the history nodes of different occurrences may intersect and coincide; coinciding nodes denote shared constituents. The carrier of an occurrence is specified by the description of the string and is part of the data of the family; the definition does not require that the symbols of the string at the positions~$J_i$ agree with the instance of the occurrence.
\end{definition}

\begin{example}
In the string ``$A$ immediately precedes $B$'' the syntactic description singles out the occurrence of a proposition, whose carrier is all positions of the string, and the occurrences of the names $A$ and $B$ with one-element carriers. The semantic description of the same string singles out, on the same positions, the occurrence of the relation of immediate precedence. The carriers of the occurrences of the two descriptions intersect.
\end{example}

The union of the histories of a superimposed family with the shared nodes identified is a finite directed graph. If the identification is consistent and the graph is acyclic, Lemma~\ref{p01:t05} applies to it, and the rank of a shared node does not depend on the history in which it is considered.

There is no single mandatory tree for all occurrences: the syntactic, semantic, logical, and rhetorical descriptions of one string define different families, which are superimposed on the same positions. Different patterns are not automatically considered independent.

The order of an occurrence refers to a declared history: one configuration may have several histories, and different expressions of one content may have different orders. One content, as a rule, also has several expressions: the set $L_{q,k}(s)$ of Subsection~\ref{p01:semantics} generally contains many strings; in the speech class of Subsection~\ref{p01:witness}, the direct and the inverse forms of one proposition are arranged in this way. Invariance of a syntactic scheme and equality of content are distinct. The order of formation is equal neither to the level of a type in Remark~\ref{p01:sch} nor to the degree of interaction of roles (Proposition~\ref{p01:t44}).

\subsection{Linguistic Expression and Semantics}
\label{p01:semantics}
This subsection separates the observable string, its structured content, and the interpretation of the content in a world. Definition~\ref{p01:d07} introduces the expression, the content, the denotation, and the parse of a string, Definition~\ref{p01:expr} introduces the expressibility of a content, and Definition~\ref{p01:att} introduces the unconditionally asserted propositions of a string. At the end the carriers of occurrences in an expression are described. Recursive denotation and the binding of roles are used, for example, in \cite[Sect.~2.2--2.4]{liang2013}; the formation of a linguistic form from a semantic structure is considered separately in \cite{shieber1990}.

One and the same string may express different contents, and one content may be expressed by different strings. The truth of a content depends also on the world that is being spoken about. Therefore three objects are distinguished: the syntactic configuration, which fixes also a concrete record, its structured content, and the denotation of this content in a world.

\begin{definition}[Expression, content, and denotation]\label{p01:d07}
For each type $q$ there are given a set of \emph{syntactic configurations}~$X_q$, a set of \emph{structured contents}~$S_q$, and functions
\begin{align*}
 d_q &: X_q\to S_q &&\text{--- the content of a configuration},\\
 y &: X_q\to\Sigma^* &&\text{--- the expression of a configuration},\\
 \operatorname{den}_{W,q} &: S_q\to Y_{W,q} &&\text{--- the denotation of a content}.
\end{align*}
Here
\begin{itemize}
\item $d_q$~--- the map of a configuration to its content;
\item $y$~--- the map of a configuration to the observable expression over the alphabet $\Sigma$;
\item $\Sigma^*$~--- the set of finite strings over $\Sigma$;
\item $W\in\mathcal W$~--- a \emph{world}, and $\mathcal W$ is the set of worlds under consideration;
\item $Y_{W,q}$~--- the carrier of denotations.
\end{itemize}
A syntactic configuration includes the choice of specific terminal forms. If the admissible expressions are given by a relation, $y$ is defined on pairs of a configuration and a chosen expression, preserving the content.

A \emph{context of use}~$k$ specifies the set of configurations admissible in it, $X_{q,k}\subseteq X_q$. A \emph{parse} of a string $x$ in a context $k$ is a configuration $c\in X_{q,k}$ with $y(c)=x$. The set of contents of the parses of a string $x$ is denoted by
\[
 \operatorname{Sem}_{q,k}(x)=
 \{d_q(c):c\in X_{q,k},\ y(c)=x\}.
\]

\emph{Compositionality} requires that for the corresponding syntactic and semantic constructors $f_X,f_S$ the equality
\[
 d(f_X(c))=f_S(d(c))
\]
hold on the domain of admissibility of $f_X$; the right-hand side is then defined. The converse requirement is not imposed.
\end{definition}
Content is not replaced by its denotation in one world. An empty denotation is not equal to undefinedness of a constructor. A context of use should be distinguished from the algebraic context of Definition~\ref{p01:d08} and from the text context of Definition~\ref{p01:d18}.

\begin{example}
Let the content of a proposition be the triple $(A,E,B)$ of two names and a relation name, and let the expression be the string ``$A$ immediately precedes $B$''. In the simplest case the denotation of a proposition in a world $W$ is its truth value: true if the pair $(A,B)$ belongs to the relation that the world $W$ assigns to the name $E$. The syntactic configuration of the string ``$B$ immediately follows $A$'' is different, while its content may be the same.
\end{example}

A content may have many expressions, and a string may have many parses. Expressibility distinguishes two cases: the content is among the interpretations of the string, or it is the only interpretation of the string.

\begin{definition}[Expressibility]\label{p01:expr}
For a content $s\in S_q$ put
\[
 L_{q,k}(s)=\{x:\operatorname{Sem}_{q,k}(x)=\{s\}\}.
\]
Here $L_{q,k}(s)$ is the set of strings that in the context $k$ have at least one parse and all of whose parses have the content $s$. The content $s$ is \emph{weakly expressible} in the context $k$ if there exists a string $x$ with $s\in\operatorname{Sem}_{q,k}(x)$, and \emph{unambiguously expressible} if $L_{q,k}(s)$ is nonempty.
\end{definition}

\begin{example}
Let a lexeme denote two different names, like the special lexeme $n_*$ of the speech class of Subsection~\ref{p01:witness}, and let both parses of a string with this lexeme be admissible in the context $k$. Then the string weakly expresses each of the two corresponding contents but belongs to none of the sets $L_{q,k}(s)$.
\end{example}

An ambiguous string may assert different things under different parses. Only what is asserted under every admissible parse is considered unconditionally asserted.

\begin{definition}[Unconditionally asserted propositions]\label{p01:att}
Let a string $x$ be a \emph{complete speech segment}, that is, a finished utterance for which the context $k$ determines the expected type $q$ and the speech act. A parse of a complete speech segment is called \emph{complete}. If $x$ has at least one complete parse, the \emph{unconditionally asserted} propositions of the string $x$ are the propositions from
\[
 \bigcap_{\substack{c\in X_{q,k}\\y(c)=x}}\operatorname{Att}_{q,k}(c).
\]
Here $\operatorname{Att}_{q,k}(c)$ is the set of propositions asserted by a complete parse $c$; for a nonassertive object it is empty. If there is no complete parse, the string has no admissible assertion.
\end{definition}
The intersection over alternative interpretations also underlies the classical construction of certain answers in databases with incomplete information \cite[formula~(1)]{libkin2015}; here it is applied to the literally asserted propositions of the admissible complete parses, not to arbitrary answers to queries.

The alternatives can be preserved explicitly. The truth of the asserted content is verified separately. A substring or a quotation does not automatically become an independent speech act.

\begin{example}
Let the string ``$n_*$ immediately precedes $B$'' have two complete parses with the contents $(A,E,B)$ and $(D,E,B)$, and let each parse assert its own proposition. Then the intersection of the sets of asserted propositions is empty, and the string has no unconditionally asserted propositions.
\end{example}

The \emph{carrier of an occurrence} in a concrete expression is the set of positions assigned to it, as in Definition~\ref{p01:d13}. When the expressions of the constituents are included in the parent expression, their carriers are included in the carrier of the parent. In a tree with concatenation of expressions, each subtree has a contiguous interval: by induction, the intervals of the children follow one another and form the interval of the parent. In the general case, overlaps, noncontiguous carriers, and ambiguous parses are possible. Nesting of carriers does not prove a compositional dependence.

\subsection{Equivalence, Distinguishability, and Admissibility of Substitution}
\label{p01:equivalence}
An abstraction is useful only if it preserves the distinctions that are essential for subsequent use. This subsection defines when two objects are indistinguishable under any further use. First strict totalization, a context, and contextual equivalence are introduced (Definition~\ref{p01:d08}), then a strong congruence (Definition~\ref{p01:strongcong}). Theorem~\ref{p01:t06} shows that contextual equivalence is the greatest strong congruence inside the kernel of the observations. Theorem~\ref{p01:t19} gives the universal property of the corresponding quotient, and Theorem~\ref{p01:t20} describes the passage to coarser observations.

For a partial algebra, a difference in the definedness of operations is itself an observable difference: if an operation is applicable to one object and not applicable to another, the objects are distinguishable. To account for this by a single rule, undefinedness is replaced by a separate value $\bot$. We use strict totalization and a criterion by contexts (cf.\ \cite[Sect.~3--5, Theorem~5 of the author's version]{kracht2006}).

\begin{definition}[Contextual equivalence]\label{p01:d08}
Let $O_q:C_q\to Y_q$ be given \emph{observations}, one for each type $q$.

\emph{Strict totalization.} Extend each carrier by an element $\bot_q$ and strictly totalize the operations: the presence of an argument $\bot$ or undefinedness of the original operation gives $\bot$ of the output type; otherwise the original result is preserved. Extend the observations by a new value for $\bot$, distinct from all the original ones.

A \emph{context} $C[-]$ is a finite typed expression built from the totalized operations, one occurrence of a \emph{hole}~$-$, and fixed admissible arguments. The identity context is included. The \emph{input} of a context is the type of the hole, and its \emph{output type} is the type of the value of the expression.

For $a,b\in C_q$ define the \emph{contextual equivalence}
\[
 a\approx_q b \quad\Longleftrightarrow\quad
 \forall C[-]\text{ with input }q,\quad O_t(C[a])=O_t(C[b]).
\]
Here
\begin{itemize}
\item $Y_q$~--- the set of values of the observation of type $q$;
\item $\bot_q$~--- the value ``undefined'' of type $q$;
\item $C[a]$~--- the value of the context when $a$ is substituted into the hole;
\item $t$~--- the output type of the context.
\end{itemize}
\end{definition}
The constants of a context are taken from all admissible carriers. The equivalence refers to the declared observations, not to all possible meaning.

\begin{example}
Let $C=\{a,b\}$, $O(a)=O(b)=0$, $f(a)=a$, and let $f(b)$ be undefined. The identity context does not distinguish the elements $a$ and $b$. The context $f(-)$ distinguishes them: $O(f(a))=0$, while $f(b)$ after totalization equals $\bot$ and is observed as a separate value. Therefore $a\not\approx b$.
\end{example}

A relation by which objects are glued together must be consistent with the operations: otherwise the result of an operation on a class would depend on the choice of a representative. For partial operations, consistency includes the coincidence of definedness.

\begin{definition}[Strong congruence]\label{p01:strongcong}
A family of equivalences $(\theta_q)_{q\in Q}$ on the carriers of a partial algebra is called a \emph{strong congruence} if for each constructor $f$ and arguments with $a_i\,\theta_{q_i}\,b_i$ for all $i$, the results $f(a)$ and $f(b)$ are either both defined or both undefined, and when defined, $f(a)\,\theta_q\,f(b)$. A strong congruence is \emph{contained in the kernel of the observations} if $\theta_q\subseteq\ker O_q$ for all $q$.
\end{definition}

\begin{theorem}[Greatest strong observational congruence]\label{p01:t06}
\begin{enumerate}
\item The relations $\approx_q$ are equivalences.
\item If $a_i\approx_{q_i} b_i$ for all arguments of $f$, then $f(a)$ and $f(b)$ are either both defined or both undefined; when defined, $f(a)\approx_q f(b)$.
\item The family $(\approx_q)_q$ is the greatest strong congruence contained in the componentwise $\ker O_q$.
\item The observations and the partial operations are well defined on the quotient sets $C_q/{\approx_q}$.
\end{enumerate}
\end{theorem}
\begin{proof}
First we describe $\approx$ through the totalization. In the totalized many-sorted algebra of Definition~\ref{p01:d08}, take the family of equivalences $\ker O_q$ for the extended observations. By Proposition~2.50 and the following remark of \cite{climent2018}, the greatest congruence inside this family is given by preservation of the equivalence under all typed translations. They are formed by successive composition of elementary one-hole contexts. A translation with a fixed argument $\bot$ gives $\bot$ by strictness and adds no distinctions. The remaining translations coincide with the contexts of Definition~\ref{p01:d08}. Therefore the restriction of the indicated congruence to the original carriers equals $\approx$. The restriction of a congruence consists of equivalences, which gives item~1.

\textit{Item~2.} In each extended carrier the class $\bot_q$ is a singleton, since the observation distinguishes it from all the original elements. From congruence it follows that the definedness of operations on equivalent arguments coincides, and, when defined, the results are equivalent.

\textit{Item~3.} Any strong congruence of the original partial algebra contained in the kernel of the observations extends to a congruence of the totalization by adding only the pairs $(\bot_q,\bot_q)$. For an argument $\bot$ both results equal $\bot$; otherwise the strong congruence applies. The extension remains in the kernel of the extended observations. Maximality of the congruence of the totalization gives maximality of its restriction. Such a passage from partial to total operations by means of strict completion is considered in the single-sorted case in Proposition~20 of \cite{nesin2011}.

\textit{Item~4.} On the quotient, definedness, the class of the result, and the observation do not depend on the representatives.
\end{proof}
A strong congruence preserving definedness corresponds to the notion of a closed congruence in the terminology of Burmeister \cite[Sect.~1.4, Propositions~1.15--1.16]{burmeister1993}; there it is established, in particular, that a partial algebra has a greatest closed congruence without the additional requirement of being contained in the kernel of given observations. Similar constructions of an observational congruence are given by Kracht (Theorem~5) \cite{kracht2006} and by Roșu and Goguen (Theorem~4 for many-sorted total hidden algebras) \cite[Sect.~2]{rosu1998}. In the single-sorted case this principle goes back to Słomiński (1974, pp.~32--33; as presented in \cite[p.~29, reference~29]{climent2016}). Here the general result \cite{climent2018} is applied to partial operations with distinguishable undefinedness.

For an arbitrary reduction of the set of contexts the proof may cease to work; Subsection~\ref{p01:finite} establishes when a reduced system of contexts gives the same congruence. If only truth in one world is observed, only the corresponding contextually observable truth is preserved. In the example after Definition~\ref{p01:d08}, where $C=\{a,b\}$, $O(a)=O(b)=0$, $f(a)=a$, and $f(b)$ is undefined, the identification of $a,b$ does not give a well-defined quotient operation, although for two defined results the weak condition of coincidence of classes is not violated.

The quotient map $\pi_q$ of Theorem~\ref{p01:t06} is the coarsest representation preserving all contextual observations; the following theorem gives its universal property.

\begin{theorem}[Universal property of a sufficient abstraction]\label{p01:t19}
Let $\pi_q:C_q\to C_q/{\approx_q}$ be the quotient of Theorem~\ref{p01:t06}, which assigns to an element its class, and let $h_q:C_q\to H_q$ be an arbitrary map, called a \emph{representation}.
\begin{enumerate}
\item All contextual observations are determined by $h_q$ if and only if
\[
 \ker h_q\subseteq\approx_q.
\]
\item This inclusion is equivalent to the existence of a map $g_q:\operatorname{im}(h_q)\to C_q/{\approx_q}$ for which $\pi_q=g_q\circ h_q$; such a map is unique.
\item If $C_q$ is finite and all contextual observations are determined by $h_q$, then the representation takes at least $|C_q/{\approx_q}|$ distinct values.
\end{enumerate}
\end{theorem}
\begin{proof}
\textit{Item~1.} If the observations are determined by the representation, equal values of $h_q$ give equal observations in all contexts, that is, $\ker h_q\subseteq\approx_q$. Conversely, under this inclusion equal values of $h_q$ lie in one class, and the observations in all contexts are constant on the classes.

\textit{Item~2.} The inclusion of kernels ensures that the definition $g_q(h_q(a))=[a]$ is correct. It is unique on the image of $h_q$ and surjective. Conversely, if $\pi_q=g_q\circ h_q$, equal values of $h_q$ give equal classes.

\textit{Item~3.} Surjectivity of $g_q$ gives the bound on the number of values.
\end{proof}
This is the universal property of factoring a map through equivalence classes, not a bound on the dimension, length, or computational cost of a representation. In contrast to the homomorphism theorem for algebras \cite[Ch.~II, Sect.~6]{burris1981}, here the representation map is not assumed to be a homomorphism. For the induced partial operations directly on $\operatorname{im}(h_q)$, the strong congruence property of $\ker h_q$ is additionally required. An internal encoding is not constructed here.

If one observation is coarser than another, then the identification by it is also coarser.

\begin{theorem}[Refinement of observations]\label{p01:t20}
Let $O_1$ be componentwise a function of $O_2$ for the same algebra, strict totalization, contexts, and separate observation of $\bot$.
\begin{enumerate}
\item $\approx_2\subseteq\approx_1$.
\item The map
\[
 [a]_2\longmapsto[a]_1
\]
is well defined, surjective, and preserves the operations and their definedness.
\end{enumerate}
\end{theorem}
\begin{proof}
\textit{Item~1.} Equality of $O_2$ in all contexts implies equality of $O_1$.

\textit{Item~2.} Correctness and surjectivity of the map follow from item~1; preservation of the operations follows from Theorem~\ref{p01:t06}.
\end{proof}
The monotonicity of this construction in many-sorted total algebras is established in Proposition~2.51 of \cite{climent2018}. The order of the quotients and the depth of the term graph are distinct.

\subsection{Transfer of k-Equivalence and Finite Systems of Contexts}
\label{p01:finite}
The subsequent sections work not with all contexts of Definition~\ref{p01:d08} but with a declared system of contexts, often finite. Here we establish when such a system gives the same congruence as all contexts, and what depth of contexts suffices for this. First, elementary contexts and k-equivalence are introduced (Definition~\ref{p01:d14} and Remark~\ref{p01:ctxform}). Then the characterization by depth (Proposition~\ref{p01:t21}), the transfer of k-equivalence (Proposition~\ref{p01:t22}), and the exact bound on depth (Theorem~\ref{p01:t23}) are proved. After that, a finite criterion of sufficiency of a system of contexts (Definition~\ref{p01:d15} and Theorem~\ref{p01:t24}) and a finite separating subsystem (Proposition~\ref{p01:t25}) are derived. At the end, the quotient structure of the language (Definition~\ref{p01:d16}) and the semantic unit (Definition~\ref{p01:unit}) are defined, and it is proved that the passage from a parse to the value of a unit preserves the operations (Lemma~\ref{p01:unit-hom}).

The statements of the subsection use only the many-sorted partial algebra with observations from Definition~\ref{p01:d08}, and finiteness of carriers, where it is needed, is stipulated explicitly. Therefore they hold for any such algebra, in particular for the mass algebra of Subsection~\ref{p01:masses}.

Throughout the subsection, the carriers are extended by the element $\bot$, the operations are strictly totalized, and the observations are extended to $\bot$, as in Definition~\ref{p01:d08}.

Each context is built from separate operations applied one after another along the path to the hole. The number of such operations is the depth of the context. Distinctions that are visible only in deep contexts appear only after several applications of operations; k-equivalence takes into account the contexts of bounded depth.

\begin{definition}[Elementary context, depth, and k-equivalence]\label{p01:d14}
An \emph{elementary context} with input $q$ is a context of the form
\[
 E[-]=f(c_1,\ldots,c_{i-1},-,c_{i+1},\ldots,c_m),
\]
where
\begin{itemize}
\item $f$~--- a constructor with input types $(q_1,\ldots,q_m)$, in which $q_i=q$, and with output type $t$;
\item $c_j\in C_{q_j}$ for $j\ne i$~--- fixed admissible arguments.
\end{itemize}
The \emph{depth} of a context equal to the composition $E_r\circ\cdots\circ E_1$ of elementary contexts is $r$; the identity context has depth~$0$. The \emph{k-equivalence} is defined on the extended carriers by recursion on $r\ge0$:
\begin{align*}
 a\approx^0_q b&\iff O_q(a)=O_q(b),\\
 a\approx^{r+1}_q b&\iff a\approx^r_q b\ \text{and}\ E[a]\approx^r_t E[b]\ \text{for all}\ E\in\mathcal E_q .
\end{align*}
Here
\begin{itemize}
\item $r$~--- the number of steps of the recursion, that is, the admissible depth of the distinguishing contexts;
\item $\mathcal E_q$~--- the set of elementary contexts with input $q$;
\item $t$~--- the output type of the context $E$.
\end{itemize}
\end{definition}

\begin{example}
Let there be one type, $C=\{0,1,2\}$, let the observation be constant, and let the only operation $s(i)=i+1$ be defined for $i<2$ and undefined at the point $2$. All three elements are $\approx^0$-equivalent. For $r=1$ the element $2$ is separated, since $s(2)=\bot$, and the classes of $\approx^1$ are $\{2\}$ and $\{0,1\}$. For $r=2$ the element $1$ is separated as well: its image $s(1)=2$ has already been separated from the image $s(0)=1$. This is a special case of item~4 of Theorem~\ref{p01:t23} for $n=3$.
\end{example}

\begin{remark}[Contexts as compositions of elementary ones]\label{p01:ctxform}
Every context of Definition~\ref{p01:d08}, as a map of the extended carriers, is either identically equal to $\bot$ or coincides with a composition of elementary contexts. Indeed, each maximal subexpression of the context without the hole is evaluated to a fixed element of the extended carrier and stands as an argument of some operation on the path from the root to the hole. If at least one such value equals $\bot$, strictness gives $\bot$ on this path and further up to the root for any argument. Otherwise each operation of the path, with the remaining arguments evaluated, is an elementary context, and the depth equals the number of operations on the path.

A context identically equal to $\bot$ does not distinguish any elements. The relation $\approx^0$ separates $\bot$ from all the original elements, and $E[\bot]=\bot$ by strictness; therefore, for every $r$, $\bot$ is equivalent only to itself.
\end{remark}

The following proposition shows that the recursive definition of k-equivalence coincides with equality of observations in all contexts of bounded depth.

\begin{proposition}[Characterization by depth]\label{p01:t21}
Let $a,b$ be elements of an extended carrier of type $q$.
\begin{enumerate}
\item For every $r\ge0$, the relation $a\approx^r_q b$ holds if and only if
\[
 O_t(C[a])=O_t(C[b])
\]
for all contexts $C$ with input $q$ of depth at most $r$, where $t$ is the output type of the context $C$.
\item The contextual equivalence of Definition~\ref{p01:d08} is the intersection of the k-equivalences: $a\approx_q b$ if and only if $a\approx^r_q b$ for all $r$.
\end{enumerate}
\end{proposition}
\begin{proof}
\textit{Item~1.} Induction on $r$. For $r=0$ the only context of depth $0$ is the identity. Suppose the statement holds for $r$. A context of depth at most $r+1$ either has depth at most $r$ or equals $C'\circ E$, where $E$ is the elementary context closest to the hole and $C'$ has depth $r$. Therefore the coincidence of observations in all contexts of depth at most $r+1$ is equivalent to the coincidence in all contexts of depth at most $r$ together with the coincidence of the observations on $E[a]$ and $E[b]$ in all contexts of depth at most $r$ for each $E$. By the induction hypothesis this is exactly $a\approx^r b$ together with $E[a]\approx^r E[b]$ for all $E$, that is, $a\approx^{r+1}b$.

\textit{Item~2} follows from Remark~\ref{p01:ctxform}: each context either is identically equal to $\bot$ and distinguishes nothing, or has finite depth.
\end{proof}

k-equivalence is transferred through a constructor with the depth decreasing by one. This is the exact form of the requirement to type objects by the remaining depth of contexts.

\begin{proposition}[Transfer of k-equivalence]\label{p01:t22}
Let $f$ be a constructor with input types $(q_1,\ldots,q_m)$ and output type $q$, and let $a_i,b_i\in C_{q_i}$ and $a_i\approx^{r+1}_{q_i}b_i$ for all $i$.
\begin{enumerate}
\item The results $f(a)$ and $f(b)$ are either both defined or both undefined.
\item When they are defined,
\[
 f(a)\approx^r_q f(b).
\]
\end{enumerate}
\end{proposition}
\begin{proof}
We replace the arguments one at a time. The elementary context
\[
 E_1[-]=f(-,a_2,\ldots,a_m)
\]
takes on $a_1$ and on $b_1$ the values $f(a_1,\ldots,a_m)$ and $f(b_1,a_2,\ldots,a_m)$. By the definition of the relation $\approx^{r+1}$ they are equivalent in the sense of $\approx^r$. Then the same argument is applied to the elementary context
\[
 E_2[-]=f(b_1,-,a_3,\ldots,a_m)
\]
and so on. The relation $\approx^r$ is an equivalence, being an intersection of kernels of observations (Proposition~\ref{p01:t21}), so for the strict totalizations $f(a)\approx^r f(b)$; this gives item~2. Since $\bot$ is equivalent only to itself, the definedness coincides, which gives item~1.
\end{proof}

The following theorem shows that the k-equivalences stabilize and gives the exact bound on the depth on finite carriers.

\begin{theorem}[Stabilization and exact bound on depth]\label{p01:t23}
\begin{enumerate}
\item $\approx^{r+1}_q\subseteq\approx^r_q$ for all $q$ and $r$.
\item If $\approx^{r+1}_q=\approx^r_q$ for all types $q$, then $\approx^s_q=\approx^r_q=\approx_q$ for all $s\ge r$.
\item Let the set of types $Q$ and all carriers $C_q$ be finite, and let
\begin{align*}
 n&=\sum_{q\in Q}|C_q|,\\
 n_0&=\sum_{q\in Q}|O_q(C_q)|.
\end{align*}
Then $\approx_q=\approx^{n-n_0}_q$ on $C_q$ for all $q$: to check contextual equivalence it suffices to use contexts of depth at most $n-n_0$.
\item The bound of item~3 is attained: for each $n\ge2$ there exists an algebra with one type, $|C|=n$ and $n_0=1$, in which $\approx^{n-2}\ne\approx^{n-1}=\approx$.
\end{enumerate}
Here $n$ is the total number of original elements of all types, and $n_0$ is the total number of distinct values of observations on them.
\end{theorem}
\begin{proof}
\textit{Item~1} follows from the definition.

\textit{Item~2.} Denote by $\Phi$ the map that sends a family of relations $\mathcal R=(\mathcal R_q)_q$ to the family
\[
 \Phi(\mathcal R)_q=\{(a,b)\in\mathcal R_q:\ (E[a],E[b])\in\mathcal R_t\ \text{for each elementary $E$ with input $q$}\}.
\]
Then $\approx^{r+1}=\Phi(\approx^r)$. If $\approx^{r+1}=\approx^r$, then $\approx^{r+2}=\Phi(\approx^{r+1})=\Phi(\approx^r)=\approx^{r+1}$, and by induction $\approx^s=\approx^r$ for $s\ge r$. By Proposition~\ref{p01:t21}, $\approx=\bigcap_s\approx^s=\approx^r$.

\textit{Item~3.} Denote by $\kappa_r$ the total number of classes of the relations $\approx^r_q$ on the original carriers of all types. The classes of the element $\bot$ do not change (Remark~\ref{p01:ctxform}), so $\kappa_0=n_0$ and $\kappa_r\le n$. As long as the family has not stabilized, at least one class of at least one type splits, and $\kappa_{r+1}\ge\kappa_r+1$. Let $r_*$ be the first index with $\approx^{r_*+1}=\approx^{r_*}$; it exists since $\kappa_r$ is bounded. Then $n\ge\kappa_{r_*}\ge n_0+r_*$, that is, $r_*\le n-n_0$, and by item~2, $\approx=\approx^{r_*}=\approx^{n-n_0}$.

\textit{Item~4.} Take one type, $C=\{0,\ldots,n-1\}$, a constant observation, and one operation $s(i)=i+1$ for $i<n-1$, undefined at the point $n-1$. Then $n_0=1$. By induction on $r$ one verifies that the classes of $\approx^r$ on $C$ for $r\le n-1$ are $\{n-1\},\ldots,\{n-r\}$ and $\{0,\ldots,n-r-1\}$: the element $n-r-1$ is separated at step $r+1$ because its image $n-r$ has already been separated, while the images of the other elements of the last class have not. All classes are singletons only for $r=n-1$; in particular, the elements $0$ and $1$ are equivalent under $\approx^{n-2}$ and are distinguished only by the context $s^{n-1}(-)$, which is defined on $0$ and undefined on $1$.
\end{proof}
The technique of item~3 is a successive refinement of a partition, known from the minimization of finite automata \cite{p01-moore1956,p01-hopcroft1971} and from bounded bisimulation \cite{p01-kanellakis1990,p01-blackburn2001}; here it is transferred to a many-sorted partial algebra with observable undefinedness, and novelty of the technique is not claimed. The example of item~4 is arranged in the same way as the image operator of the object description under a depth restriction in the speech class of Subsection~\ref{p01:witness}: distinctions by the remaining depth budget require deep contexts.

We pass to declared systems of contexts. The subsequent sections specify not all contexts but a declared set of them, and one needs to know when such a set distinguishes the same objects as all contexts.

\begin{definition}[System of contexts and its equivalence]\label{p01:d15}
A \emph{system of contexts} is a family $\mathcal K=(\mathcal K_q)_{q\in Q}$, where $\mathcal K_q$ is a set of contexts with input $q$ containing the identity context. Its equivalence on an extended carrier of type $q$ is given by the formula
\[
 a\approx^{\mathcal K}_q b\iff O_t(C[a])=O_t(C[b])\ \text{for all $C\in\mathcal K_q$},
\]
where $t$ is the output type of the context $C$. The system is \emph{sufficient} if $\approx^{\mathcal K}_q=\approx_q$ on $C_q$ for all $q$.
\end{definition}

\begin{theorem}[Finite criterion of sufficiency of a system of contexts]\label{p01:t24}
\begin{enumerate}
\item A system of contexts $\mathcal K$ is sufficient if and only if its equivalence is preserved by every elementary context: for every elementary context $E$ with input $q$ and output type $t$ and all $a,b\in C_q$
\[
 a\approx^{\mathcal K}_q b\ \Longrightarrow\ E[a]\approx^{\mathcal K}_t E[b].
\]
\item If the set of types, all carriers, the set of constructors, and all $\mathcal K_q$ are finite, the condition of item~1 is checked by a finite enumeration.
\item If the set of types, the carriers, and the set of constructors are finite, then the system of compositions of at most $n-n_0$ elementary contexts is finite and sufficient.
\end{enumerate}
\end{theorem}
\begin{proof}
\textit{Item~1.} Suppose the condition holds. The identity context in $\mathcal K_t$ separates $\bot$ from the original elements, and $E[\bot]=\bot$, so the condition also holds for the pairs of the extended carrier. By induction on depth (Remark~\ref{p01:ctxform}) we obtain $C[a]\approx^{\mathcal K}C[b]$ for each context $C$ when $a\approx^{\mathcal K}b$; for a context identically equal to $\bot$ this is obvious. Applying the identity context from $\mathcal K$ to $C[a]$ and $C[b]$, we obtain $O(C[a])=O(C[b])$ for all contexts, that is, $a\approx b$. The converse inclusion $\approx\subseteq\approx^{\mathcal K}$ holds because $\mathcal K$ consists of contexts. Conversely, if $\approx^{\mathcal K}=\approx$, the condition holds by Theorem~\ref{p01:t06}: an elementary context is an operation with the remaining arguments fixed, and they are equivalent to themselves.

\textit{Item~2.} For finite carriers and a finite set of constructors, there are finitely many elementary contexts, so the enumeration is finite.

\textit{Item~3.} There are also finitely many compositions of at most $n-n_0$ elementary contexts; their equivalence equals $\approx^{n-n_0}$ by Proposition~\ref{p01:t21} and coincides with $\approx$ by Theorem~\ref{p01:t23}.
\end{proof}
The criterion uses only the partial algebra and the observations. Therefore it applies to any many-sorted partial algebra with observations, including algebras whose carriers do not consist of linguistic configurations. If a system is not closed under elementary contexts, the transfer of a congruence through an operation remains exact in the form of the transfer of equivalence by Proposition~\ref{p01:t22}. On any finite domain, a sufficient finite system of contexts exists by item~3, and its existence need not be assumed.

A smaller system suffices to distinguish a finite number of classes.

\begin{proposition}[Finite separating subsystem]\label{p01:t25}
Let $X\subseteq C_q$ meet exactly $k$ classes of the relation $\approx_q$, and let $r_0=|O_q(X)|$ be the number of distinct immediate observations. There exists a system $\mathcal K'_q$ containing the identity context and at most $k-r_0$ additional contexts such that for $x,y\in X$
\[
 x\approx_q y\iff O_t(C[x])=O_t(C[y])\ \text{for all $C\in\mathcal K'_q$}.
\]
\end{proposition}
\begin{proof}
The observation in each context is constant on the classes of the relation $\approx_q$. Consider the partition of the $k$ classes meeting $X$ by immediate observations. It consists of $r_0$ blocks. If two distinct classes remain in one block, then by the definition of $\approx_q$ there exists a context distinguishing them. Add this context to the system and refine the partition by the joint observations. The number of blocks increases by at least one, since the former blocks are not merged. After at most $k-r_0$ such refinements all blocks will be singletons. The converse implication follows from the constancy of the observations on the classes.

If $X$ is empty, the identity context suffices. In the remaining cases $r_0\ge1$, hence
\[
 |\mathcal K'_q|\le 1+k-r_0\le k.
\]
\end{proof}
This way of choosing a separating system is known in the theory of testing of finite automata \cite[Sect.~4.2]{p01-lee-yannakakis1996}. Here it is applied to the contexts of a partial algebra with observable undefinedness. If a separate context is chosen in advance for each pair of classes, the former coarser bound $1+k(k-1)/2$ is obtained. Separation of the classes on $X$ does not mean sufficiency of the system $\mathcal K'$ in the sense of Definition~\ref{p01:d15}: for the transfer of operations, Theorem~\ref{p01:t24} or the transfer of equivalence by Proposition~\ref{p01:t22} is needed.

The subsequent sections compare objects of language not individually but by the classes of contextual equivalence, and only on that part of the language that is represented by the declared realizations.

\begin{definition}[Quotient structure of language and its covered part]\label{p01:d16}
The \emph{quotient structure} of a partial algebra with observations $A=\bigl((C_q)_q,F,(O_q)_q\bigr)$ is the family
\[
 L_q=C_q/{\approx_q}
\]
with the induced partial operations and observations (Theorem~\ref{p01:t06}); the notation is $L=A/{\approx}$.

For a sufficient system of contexts $\mathcal K$, the \emph{signature} of an element $a\in C_q$ is the tuple
\[
 P_q(a)=\bigl(O_t(C[a])\bigr)_{C\in\mathcal K_q}.
\]

Let a family of \emph{reached} objects $A^{\mathrm{reach}}_q\subseteq C_q$ be given. The \emph{covered part} of the quotient structure is the family
\[
 L^{\mathrm{cov}}_q=\{[a]:a\in A^{\mathrm{reach}}_q\}\subseteq L_q .
\]
Here $[a]$ is the class of the element $a$ under the relation $\approx_q$.
\end{definition}
By Definition~\ref{p01:d15}, $a\approx_q b$ if and only if $P_q(a)=P_q(b)$.

Reached objects are, for example, those that have instances in a declared family of texts; the statements of correspondence in the subsequent sections refer to the covered part. A type may account for the remaining depth budget in the sense of Proposition~\ref{p01:t22}.

If an object is ambiguous, it is represented by the joint distribution of Subsections~\ref{p01:law} and~\ref{p01:masses} rather than by a chosen interpretation. For indistinguishable hidden meanings, the object is a class rather than a hidden value. If the relative masses of the alternatives or the shared variables are essential, they enter the preserved interface of the object.

When matching with a model, the family of linguistic observations is fixed before the analysis of its computations. A family of observations that is too poor does not distinguish objects that the operations distinguish.

\begin{example}
In the world of Subsection~\ref{p01:example}, the propositions $(A,E,B)$ and $(B,E,C)$ are both true and coincide in the observation of truth. With a depth budget for one application of $\operatorname{Path}$, the context $\operatorname{Path}(\square,(B,E,C))$ separates them. In the first case a path from $A$ to $C$ is obtained; in the second the operation is undefined because of the mismatch of the middle name. Therefore a system restricted to the observation of truth is insufficient for this operation.
\end{example}

A pattern specifies a scheme and the set of its instances (Definition~\ref{p01:d02}). To establish which of them are equivalent for further use, we apply Definition~\ref{p01:d16} to the algebra of contents. In it $C_q=S_q$, and the operations are the semantic constructors.

\begin{definition}[Semantic unit]\label{p01:unit}
Consider the algebra of contents: its carriers are $C_q=S_q$, and its operations are the semantic constructors. A \emph{semantic unit} is a pair $(q,[s])$, where $q$ is the type of the content $s$ and $[s]$ is its class under the contextual equivalence of Definition~\ref{p01:d08}. For a fixed type, the class $[s]$ is called the \emph{value} of the unit. A parse $c\in X_q$ \emph{expresses} the unit $(q,[d_q(c)])$.
\end{definition}
Two contents of one type give one value if and only if their signatures in a sufficient system of contexts coincide. Each admissible parse $c\in X_q$ corresponds to such a unit, since the content $d_q(c)$ belongs to its class.

\begin{example}
In Subsection~\ref{p01:example}, the expressions ``A immediately precedes B'' and ``B immediately follows A'', under the parse as a proposition, have the same content $(A,E,B)$ and therefore express one semantic unit.
\end{example}

If a string $x$ admits several parses, we preserve all admissible alternatives, and in the probabilistic setting also their dependences and relative masses.

The passage from a parse to the value of a unit preserves the operations: the value of a composite expression is computed from the values of its parts.

\begin{lemma}[Passage from a parse to the value of a unit]\label{p01:unit-hom}
Let $\pi_q$ be the quotient map of the algebra of contents from Theorem~\ref{p01:t19}, and let
\[
 \varphi_q(c)=\pi_q(d_q(c))=[d_q(c)].
\]
Let $f_X$ be a syntactic constructor, $f_S$ the corresponding semantic constructor, and $\bar f_S$ the operation on classes induced by it. Then for each admissible tuple of arguments $\mathbf c$ of the constructor $f_X$
\[
 \varphi(f_X(\mathbf c))
 =\pi(f_S(d(\mathbf c)))
 =\bar f_S(\varphi(\mathbf c)).
\]
Here, on tuples of arguments, the maps act componentwise, each in its own type. Thus the family $\varphi_q$ defines a homomorphism on the admissible syntactic constructions.
\end{lemma}
\begin{proof}
The first equality follows from the compositionality condition in Definition~\ref{p01:d07}, the second from Theorem~\ref{p01:t06}.
\end{proof}
For the grammar of Subsection~\ref{p01:witness}, the compositionality condition is verified in Theorem~\ref{p01:t09}.

One semantic unit may occur several times. In a term graph we distinguish its separate occurrences. In Definition~\ref{p01:ya3}, an accumulated unit is specified by the sequence of types of occurrences from the first level of the chosen hierarchy up to and including the one under consideration.

\subsection{Composite Regularities and Closure of Semantic Operations}
\label{p01:operations}
A composite content must admit not only a description but also further use in a correct inference. This subsection defines a semantic operation and the correctness of an inference (Definition~\ref{p01:d09}), proves the basic properties of the composition of relations (Lemma~\ref{p01:t08}), and introduces the description of a law as a linguistic object (Definition~\ref{p01:d10}).

A semantic operation transforms contents into a content. An inference is a special case in which the operation transfers the truth of the premises to the result.

\begin{definition}[Semantic operation and correctness of inference]\label{p01:d09}
A \emph{semantic operation} is a partial function
\[
 R:S_{q_1}\times\cdots\times S_{q_m}\rightharpoonup S_q
\]
with a given domain of definition. For propositions, a predicate $\operatorname{True}_W(p)$ is given: the truth of a proposition $p$ in a world $W$. An inference is \emph{correct} under the declared conditions of the world and of applicability if the definedness of the operation, the truth of all propositional premises, and the fulfillment of the additional conditions imply the truth of the propositional result. For object and relational operations, a corresponding \emph{denotational contract} is specified instead of truth, that is, a requirement on the denotation of the result.
\end{definition}
Expressibility of the result separately requires nonemptiness of $L_{q,k}(s)$ in the required context (Definition~\ref{p01:expr}). Not every rearrangement of a configuration is a logical inference. The main example of a correct operation is the composition of relations.

\begin{lemma}[Composition of relations]\label{p01:t08}
Let $U$ be a set, and for binary relations $E,F\subseteq U\times U$ let their \emph{composition} be given by the formula
\[
 E;F=\{(a,c):\exists b,\ (a,b)\in E\ \land\ (b,c)\in F\}.
\]
\begin{enumerate}
\item Composition is associative: $(E;F);G=E;(F;G)$ for any relations $E,F,G\subseteq U\times U$.
\item From $E(a,b)$ and $F(b,c)$ it follows that $(E;F)(a,c)$.
\end{enumerate}
\end{lemma}
\begin{proof}
\textit{Item~1.} Membership of a pair $(a,d)$ in the relation $(E;F);G$ is equivalent to the existence of $b,c$ with $E(a,b)$, $F(b,c)$, $G(c,d)$. The same formula defines $E;(F;G)$.

\textit{Item~2.} The element $b$ is a common witness.
\end{proof}
Associativity of relations does not identify syntactic trees and does not extend to arbitrary constructors. Two independent existential statements may have different witnesses $b_1,b_2$ of the same set, so a common path does not follow from them. For named atoms, the commonality of the name ensures compatibility. The absence of a derivable path does not prove falsity of an arbitrary fact.

\begin{example}
Let $a,b,c$ be distinct. The relations $\{(a,b)\}$ and $\{(b,c)\}$ give a nonempty composition in only one order, so composition is not commutative. For the relation $E=\{(a,b),(b,c)\}$, from $E(a,b)$ and $E(b,c)$ it follows that $E^2(a,c)$, where $E^2=E;E$, but not necessarily $E(a,c)$: here the pair $(a,c)$ does not belong to $E$.
\end{example}

A law describes one relation through others, for example the relation ``precedes through one object'' through the composition of immediate precedence with itself. The description of a law is itself a linguistic object: it can be stated before it is known whether it is true.

\begin{definition}[Description of a law]\label{p01:d10}
A \emph{description of a law} is a structured linguistic object containing the name of the relation being defined and a formal expression in terms of other relations. Its truth is the equality of the corresponding relations in the world.
\end{definition}
The name of a relation, the description of a law, and a proposition with the given relation are distinct. Propositions with the name $r$ and different possible definitions of $r$ can be expressed before the true definition is established. An algorithm for discovering an unknown law is not constructed in this chapter.

\begin{example}
In the speech class of Subsection~\ref{p01:witness}, the description of a law with the name $r$ and the expression $E;E$ is true in a world $W$ when the relation that the world assigns to the name $r$ coincides with $E;E$.
\end{example}

\medskip\noindent\textbf{Part II. The probabilistic law of language.} An incomplete text specifies a probabilistic law of continuations and interpretations rather than a single content. The second part introduces this law and proves general statements about it on which the subsequent sections rely. These are the refinement law, the block masses and their composition, the congruence on masses, identification by contexts, properties of recognition of an incomplete pattern, stability of observation classes, and the decomposition of role functions into individual and joint components. Throughout the second part, finite languages are considered: a finite alphabet, a bounded length of texts, and a finite set of labeled realizations.

\subsection{The Law of Language and Partial Observation}
\label{p01:law}
This subsection introduces a finite probabilistic language (Definition~\ref{p01:d17}), continuation laws and text contexts (Definition~\ref{p01:d18}), the hierarchy of continuation observations (Definition~\ref{p01:d19}), and the joint distribution of an incomplete text (Definition~\ref{p01:d20}). Then Proposition~\ref{p01:t28} proves the refinement law under the addition of an observation and the statement that a generating process on semantic objects realizes the law of language.

A probabilistic language specifies not only a set of texts but also the probability of each of them together with its hidden structure. One and the same text may have different interpretations with different probabilities; therefore the probability is specified on complete labeled outcomes, and the law on texts is obtained from it.

\begin{definition}[Finite probabilistic language]\label{p01:d17}
Let $\Sigma$ be a finite alphabet with a distinguished end symbol $\mathrm{EOS}\in\Sigma$, and let $N\ge1$ be the length bound. A \emph{text} is a string $y_1\cdots y_n$ with $n\le N$ in which $y_n=\mathrm{EOS}$ and the symbol $\mathrm{EOS}$ does not occur earlier. The set of texts is denoted by $\mathcal T$. A \emph{finite probabilistic language} is a tuple $(\Omega,\mu,Y,\mathbf s)$, where
\begin{itemize}
\item $\Omega$~--- a finite set of complete labeled \emph{realizations};
\item $\mu$~--- a probability on $\Omega$ with $\mu(\omega)>0$ for all $\omega$;
\item $Y:\Omega\to\mathcal T$~--- the manifestation: the text of a realization;
\item $\mathbf s(\omega)$~--- the structured content of a realization: a configuration of Part~I with a declared term graph and, if necessary, a world $W$, the type $p(\omega)$ of a distinguished occurrence of a pattern, and the assignment of its roles $a(\omega)$.
\end{itemize}
The \emph{law of language} on texts is the image measure:
\[
 P(y)=\mu\{\omega:Y(\omega)=y\},\qquad y\in\mathcal T .
\]
\end{definition}
Different realizations may have the same text: alternative interpretations of one text are different realizations. The type of the distinguished occurrence is fixed for a complete realization, so the object of study does not change as observations arrive.

It is not required that the hidden roles be uniquely recoverable from the text. Factorization of the law, independence of roles, and uniqueness of the parse are not assumed.

\begin{example}
Let $\Sigma=\{a,\mathrm{EOS}\}$, $N=2$, $\Omega=\{\omega_1,\omega_2,\omega_3\}$, let the measure $\mu$ be uniform, $Y(\omega_1)=Y(\omega_2)=a\,\mathrm{EOS}$, $Y(\omega_3)=\mathrm{EOS}$, and let the realizations $\omega_1$ and $\omega_2$ have different contents. Then the law of language is $P(a\,\mathrm{EOS})=2/3$ and $P(\mathrm{EOS})=1/3$, and the realizations $\omega_1$ and $\omega_2$ are two interpretations of one text.
\end{example}

An incomplete text is observed by a prefix. The following definition describes the set of realizations with a given prefix and the law of the remaining part of the text.

\begin{definition}[Cylinder, continuation law, and text context]\label{p01:d18}
For a string $x$ over $\Sigma$ without the symbol $\mathrm{EOS}$, the \emph{cylinder} is the set of realizations whose text begins with $x$:
\[
 \Omega_x=\{\omega:Y(\omega)\ \text{begins with}\ x\},\qquad P(x)=\mu(\Omega_x).
\]
For a complete text the cylinder is $\{Y=y\}$, and the notations agree. For $P(x)>0$, the \emph{continuation law} of the prefix $x$ is given on strings $w$ by the formula
\[
 P_x(w)=\frac{P(xw)}{P(x)} .
\]
A \emph{text context} for a set of prefixes $X$ is a string $c$ with $P(xc)>0$ for all $x\in X$; the \emph{contextual continuation law} is the law
\[
 p^c_x=P_{xc}.
\]
A family of strings $\mathcal C$ is \emph{admissible} for $X$ if each of its elements is a text context for $X$. Here
\begin{itemize}
\item $x$~--- a prefix, that is, an observed beginning of a text;
\item $w$~--- a continuation of the prefix;
\item $P(x)$~--- the mass of the cylinder of the prefix $x$;
\item $c$~--- a text context, and $p^c_x$ is the continuation law after the prefix $x$ and the context $c$.
\end{itemize}
\end{definition}
A text context is a continuation string; it should be distinguished from the algebraic context of Definition~\ref{p01:d08}, which applies operations to content. A text context expresses an algebraic one only if the law of language makes the observation of the latter a function of the contextual continuation law (Proposition~\ref{p01:t37} and Definition~\ref{p01:d29}). The continuation $w$ in the formula $P_x(w)$ may be incomplete: then $P_x(w)$ is the probability that the remaining text begins with $w$.

\begin{example}
In the language of the previous example, the cylinder of the prefix $a$ is $\{\omega_1,\omega_2\}$, so $P(a)=2/3$. The continuation law of the prefix $a$ is concentrated on the end symbol: $P_a(\mathrm{EOS})=1$.
\end{example}

The observation of a continuation can be carried out at different levels of detail: from the choice of a grammar branch to the complete text.

\begin{definition}[Hierarchy of continuation observations]\label{p01:d19}
Let $\mathcal W$ be a finite set of complete continuations, that is, of strings that can extend a prefix to a text; it contains every complete continuation that has positive probability for at least one of the prefixes under consideration. A \emph{hierarchy of observations} is a sequence of maps
\[
 C_j:\mathcal W\to\mathcal O_j,\qquad j=0,\ldots,k,
\]
where
\begin{itemize}
\item $\mathcal O_j$~--- the set of values of the observation of level $j$;
\item $C_0$ is constant;
\item $C_k$ is injective, that is, it observes the continuation completely;
\item $C_{j-1}=g_j\circ C_j$ for some maps $g_j$: each coarser observation is determined by a more detailed one.
\end{itemize}
The \emph{law of level} $j$ of a prefix $x$ is the image of the continuation law: $p^{(j)}_x=(C_j)_\#P_x$.
\end{definition}
Since $p^{(j-1)}_x=(g_j)_\#p^{(j)}_x$, equality of the level-$j$ laws of two prefixes implies equality of the laws of all coarser levels. The levels may be joint refinements of several branches of the language. The observations are common to all compared prefixes; the external arguments of the observation maps are included in the interface or fixed.

\begin{example}
In the speech class of Subsection~\ref{p01:witness}, the first level may observe the choice of the direct or the inverse form of a proposition, the second the whole proposition, and the last the entire remaining text.
\end{example}

The hidden structure of an incomplete text is described by the joint law of its components given a prefix: which interpretations and patterns are realized together and with what probabilities.

\begin{definition}[Joint distribution]\label{p01:d20}
Let $S=(S_1,\ldots,S_k)$ be a joint configuration of alternative interpretations and simultaneously realized patterns, that is, a map
\[
 S:\Omega\to\mathcal S_1\times\cdots\times\mathcal S_k,
\]
determined by the content $\mathbf s(\omega)$; here $\mathcal S_i$ is the set of values of the component $S_i$. For a prefix $x$ with $P(x)>0$ put
\begin{align*}
 M_x(s)&=\mu\bigl(\Omega_x\cap\{S=s\}\bigr) &&\text{--- the mass of the configuration $s$ at the prefix $x$},\\
 R(x)&=M_x/P(x) &&\text{--- the joint distribution of the prefix $x$}.
\end{align*}
\end{definition}
The marginals of a joint distribution do not determine it.

\begin{example}
The uniform measures on the sets
\[
 \{(0,0),(1,1)\}\qquad\text{and}\qquad\{(0,1),(1,0)\}
\]
have the same uniform marginals, but the event $S_1=S_2$ has probabilities $1$ and $0$ under them.
\end{example}

Therefore shared roles and the relative masses of alternatives are preserved in the object (Theorem~\ref{p01:t26}, Subsection~\ref{p01:masses}). The common mass factor of $M_x$ can be eliminated only if the declared operations are insensitive to it (Theorem~\ref{p01:t33}).

Reading the next symbol refines the continuation law by the formula of conditional probability. The following proposition records this refinement and shows that a process that chooses symbols by the refined laws generates the same law.

\begin{proposition}[Refinement law and generating process]\label{p01:t28}
\begin{enumerate}
\item If $P(xa)>0$, then for all strings $w$
\[
 P_{xa}(w)=\frac{P_x(aw)}{P_x(a)} .
\]
\item Suppose $P_x(w)=P_{x'}(w)$ for all strings $w$ of length at most $h$, and $P_x(a)>0$ for a string $a$ of length $|a|\le h$. Then $P_{x'}(a)=P_x(a)>0$ and $P_{xa}(w)=P_{x'a}(w)$ for all $w$ of length at most $h-|a|$.
\item Suppose that each state $\sigma$ from a set $\Sigma_{\mathrm{st}}$ is assigned a law $P_\sigma$ on strings, where $P_\sigma(w)$ is the probability that the generated string begins with~$w$, and a refinement $\sigma\mapsto D_a\sigma$, defined when $P_\sigma(a)>0$, with
\[
 P_{D_a\sigma}(w)=\frac{P_\sigma(aw)}{P_\sigma(a)} .
\]
A process that from a state $\sigma$ chooses the next symbol $a$ with probability $P_\sigma(a)$ and moves to $D_a\sigma$ generates strings $a_1a_2\cdots a_n$ with probabilities $P_\sigma(a_1\cdots a_n)$.
\end{enumerate}
\end{proposition}
\begin{proof}
\textit{Item~1:}
\[
P_{xa}(w)=P(xaw)/P(xa)=\bigl(P(xaw)/P(x)\bigr)\big/\bigl(P(xa)/P(x)\bigr).
\]
\textit{Item~2:} $P_{x'}(a)=P_x(a)$ by assumption, and for $|w|\le h-|a|$ the string $aw$ has length at most $h$, and item~1 gives the equality of the refined laws.

\textit{Item~3} is proved by induction on $n$: the probability of the first symbol equals $P_\sigma(a_1)$, and by the refinement condition
\[
 P_\sigma(a_1)\,P_{D_{a_1}\sigma}(a_2\cdots a_n)=P_\sigma(a_1a_2\cdots a_n).
\]
If $P_\sigma(a_1)=0$, the process generates no strings beginning with $a_1$, and both sides are zero.
\end{proof}
Item~2 means that equality of the continuation laws up to the horizon $h$ is preserved by a refinement with the passage to the horizon $h-|a|$; the horizon enters the type, and the family of continuations is closed under residual continuations. Item~3 applies to the prefixes themselves ($\sigma=x$, $D_ax=xa$), to any of their quotients that determines the continuation law and is consistent with refinement, and to the joint distribution $R(x)$ if the law of the future depends on the prefix only through the hidden configuration. This is a law of language, not a statement about any computation.

\subsection{The Mass Algebra}
\label{p01:masses}
The joint law of language is often given by a product of nonnegative factors, and for the further use of a block of factors its mass on the interface suffices. This subsection introduces a factor system and block masses (Definition~\ref{p01:d21}, Theorem~\ref{p01:t29}, and Proposition~\ref{p01:t30}), the kernels of unfinished fragments and their operators (Definition~\ref{p01:d22} and Proposition~\ref{p01:t31}), the linear form of constructors on masses (Definition~\ref{p01:d23} and Proposition~\ref{p01:t32}), and the mass algebra as a partial algebra with observations (Definition~\ref{p01:d24}). The results of Subsections~\ref{p01:equivalence} and~\ref{p01:finite} are then applied to the mass algebra (Theorem~\ref{p01:t33} and Corollary~\ref{p01:t34}).

The multipliers of the joint law, or factors, each depend on a few variables: on the lexical choice, on the admissibility of a constructor, on the world. A group of factors has a total weight on the variables that it shares with the other factors and with an external observer. This weight is called the mass of the block.

\begin{definition}[Factor system and block mass]\label{p01:d21}
A \emph{finite factor system} is given by a finite set $V$ of typed variables with finite carriers and a family of nonnegative \emph{factors}
\[
 \psi_j:\operatorname{Val}(V_j)\to\mathbb R_{\ge0},\qquad V_j\subseteq V,\ j\in J .
\]
Each variable enters at least one factor: $V=\bigcup_{j\in J}V_j$. The unnormalized joint law of the system is
\[
 \Psi(v)=\prod_{j\in J}\psi_j(v|_{V_j}),\qquad v\in\operatorname{Val}(V).
\]
For a \emph{block} of factors $A\subseteq J$ put $V_A=\bigcup_{j\in A}V_j$. The \emph{interface} of a block $I_A\subseteq V_A$ contains all variables from $V_A$ that enter factors outside $A$, and all required observable and output roles of the block. The \emph{mass of a block} on the interface is
\[
 m_A(i)=\sum_{\substack{w\in\operatorname{Val}(V_A)\\ w|_{I_A}=i}}\ \prod_{j\in A}\psi_j(w|_{V_j}),\qquad i\in\operatorname{Val}(I_A).
\]
Here
\begin{itemize}
\item $J$~--- the finite set of indices of the factors;
\item $V_j$~--- the variables of the factor $\psi_j$;
\item $V_A$~--- the variables of the block $A$;
\item $i$~--- a value of the interface of the block.
\end{itemize}
\end{definition}
Factorization is a separate probabilistic contract, not a consequence of Definition~\ref{p01:d01}. Lexical observations, admissibility of constructors, the world $W$, bonds, and rules may be separate factors; observations of the unfinished fragment $x$ enter as indicators or conditional probabilities. Each factor enters exactly one block; a factor that depends on several regions is counted once, and its bonds remain on the interface.

Zero masses are admissible. A tree structure, binarity, independence of semantic roles, and uniqueness of the parse are not assumed.

\begin{example}
Let $V=\{s,t\}$, and let the factors be $\psi_1(s)$ and $\psi_2(s,t)$. For the block $A=\{1\}$ the variable $s$ enters a factor outside the block, so $I_A=\{s\}$ and $m_A(s)=\psi_1(s)$. For the block $A=\{1,2\}$ with the required output $t$ the interface is $\{t\}$, and the mass is $m_A(t)=\sum_s\psi_1(s)\psi_2(s,t)$.
\end{example}

The mass of the block of an observed fragment is the same for all contexts: the continuation law is obtained by combining it with the mass of the context.

\begin{theorem}[Factorization of the law through the block mass]\label{p01:t29}
Let $J=A\sqcup B$, where the block $A$ contains the factors of the observed fragment $x$ and the block $B$ contains the factors of the context $c$ and of the continuation. Let the continuation variable $Y_B$ lie in $V_B\setminus V_A$, and let the interface $I_A$ contain $V_A\cap V_B$. Put
\[
 k_c(i,y)=\sum_{\substack{w\in\operatorname{Val}(V_B)\\ w|_{V_B\cap I_A}=i|_{V_B\cap I_A},\ w(Y_B)=y}}\ \prod_{j\in B}\psi_j(w|_{V_j}),\qquad i\in\operatorname{Val}(I_A).
\]
Here $k_c(i,y)$ is the mass of the block $B$ at the value $i$ of the interface of the block $A$ and the value $y$ of the continuation.
\begin{enumerate}
\item For each value $y$
\[
 \sum_{\substack{v\in\operatorname{Val}(V)\\ v(Y_B)=y}}\Psi(v)=\sum_{i\in\operatorname{Val}(I_A)}m_A(i)\,k_c(i,y).
\]
\item For positive total mass the continuation law is
\[
 P(y\mid x,c)=\frac{\sum_i m_A(i)\,k_c(i,y)}{\sum_{i,y'}m_A(i)\,k_c(i,y')} .
\]
\end{enumerate}
\end{theorem}
\begin{proof}
\textit{Item~1.} Since $V_A\cap V_B\subseteq I_A$, the set $V$ is partitioned into $I_A$, $V_A\setminus I_A$, and $V_B\setminus I_A$. The sum over $v$ splits into a sum over $i\in\operatorname{Val}(I_A)$ and sums over the two remaining parts. The factors of the block $A$ depend on $i$ and on the variables $V_A\setminus I_A$, the factors of the block $B$ on $i|_{V_B\cap I_A}$ and on the variables $V_B\setminus I_A$. By distributivity the sum splits into the product $m_A(i)\,k_c(i,y)$. This is a special case of Theorem~\ref{p01:t26} for the semiring $(\mathbb R_{\ge0},+,\times)$ with two blocks.

\textit{Item~2.} Normalization over $y$ gives the formula for the continuation law.
\end{proof}
Theorem~\ref{p01:t15} is the Boolean case of the same computation. The formula is a known technique of sums of products; what is essential here is the preservation of all shared roles and parameters on the interface and the fact that the mass $m_A$ is the same for all contexts $c$.

The mass of a block is itself an object of the same nature, so blocks can be combined repeatedly.

\begin{proposition}[Composition of blocks]\label{p01:t30}
Let $A_1,\ldots,A_m\subseteq J$ be pairwise disjoint blocks, let $A=\bigcup_l A_l$, and let the interfaces $I_{A_l}$ contain all variables shared with factors outside $A_l$ and all variables from $I_A\cap V_{A_l}$.
\begin{enumerate}
\item The mass of the combined block is
\[
 m_A(i)=\sum_{\substack{u\in\operatorname{Val}(V')\\ u|_{I_A}=i}}\ \prod_{l=1}^m m_{A_l}\bigl(u|_{I_{A_l}}\bigr),\qquad V'=\bigcup_l I_{A_l},
\]
that is, it is obtained as the product of the masses of the parts, summed over the variables that are no longer needed by any external factor.
\item Let the input of a constructor be the roles $s_1,\ldots,s_m$ of blocks with masses $m_1,\ldots,m_m$, let the constructor itself be given by a nonnegative factor $F$ of the variables $t,s_1,\ldots,s_m$, and let the blocks have no other shared variables. Then
\[
 m_{\mathrm{parent}}(t)=\sum_{s_1,\ldots,s_m}F(t,s_1,\ldots,s_m)\prod_{l=1}^m m_l(s_l).
\]
\end{enumerate}
\end{proposition}
\begin{proof}
\textit{Item~1.} Each variable from $I_A$ belongs to some $V_{A_l}$ and therefore lies in $I_{A_l}$ by assumption, so $I_A\subseteq V'$. The interfaces $I_{A_l}$ satisfy the inclusion of Theorem~\ref{p01:t26} for the blocks $A_1,\ldots,A_m$ with outputs $O=I_A$, and the marginals of these blocks on the interfaces equal $m_{A_l}$. Theorem~\ref{p01:t26} for the semiring $(\mathbb R_{\ge0},+,\times)$ gives the formula.

\textit{Item~2} is obtained by combining the blocks $A_1,\ldots,A_m$ with interfaces $\{s_l\}$ and the block consisting of the single factor $F$ with interface $\{t,s_1,\ldots,s_m\}$; the interface of the combined block is $\{t\}$, and the mass of a single-factor block on its interface equals $F$ itself.
\end{proof}
For correlated inputs, instead of the product $\prod_l m_l(s_l)$ a joint mass is needed, for example $m_{12}(s_1,s_2)$, or the shared parameter must be preserved on the interface. The operation is the same for an object of any order, so the result admits further encapsulation. The order of formation is determined by the history (Definition~\ref{p01:d06}), not by the number of coordinates of the mass.

An unfinished fragment specifies not only a mass but also a transition between semantic states. Its kernel is arranged like a transition matrix: it shows how plausible it is to observe the fragment for each pair of an input state and an output state.

\begin{definition}[Kernel of a fragment and its operator]\label{p01:d22}
The \emph{kernel} of an unfinished fragment $x$ is a nonnegative matrix $K=K_x:S\times T\to\mathbb R_{\ge0}$, where $K(s,t)$ is the joint likelihood of observing $x$ and of the transition from the input semantic state $s\in S$ to the output state $t\in T$. For a distribution $\pi$ on $S$, written as a row vector, with $\pi K\mathbf 1>0$, the \emph{fragment operator} is
\[
 \Phi_K(\pi)=\frac{\pi K}{\pi K\mathbf 1}.
\]
Here
\begin{itemize}
\item $S$ and $T$~--- the finite sets of input and output \emph{semantic states} of the fragment;
\item $\mathbf 1$~--- a column of ones.
\end{itemize}
A \emph{projective object} $[m]$ is a nonzero nonnegative mass $m$ up to a positive factor.
\end{definition}

\begin{example}
Let $S=T$, and let the kernel be diagonal: $K(s,s)=e(s)$ and $K(s,t)=0$ for $s\ne t$. Then the fragment operator is a Bayesian update: $\Phi_K(\pi)(s)=\pi(s)e(s)/\sum_{s'}\pi(s')e(s')$.
\end{example}

\begin{proposition}[Fragment operators]\label{p01:t31}
\begin{enumerate}
\item If kernels $K:S\times T\to\mathbb R_{\ge0}$ and $L:T\times U\to\mathbb R_{\ge0}$ are such that $\pi K\mathbf 1>0$ and $\pi KL\mathbf 1>0$, then $\Phi_K(\pi)L\mathbf 1>0$ and
\[
 \Phi_L\bigl(\Phi_K(\pi)\bigr)=\Phi_{KL}(\pi).
\]
\item Sequential composition is well defined on projective objects: $[\pi K]$ depends only on $[\pi]$, and $\Phi_{\lambda K}=\Phi_K$ for $\lambda>0$.
\item The sum of alternatives is not defined on projective objects:
\begin{align*}
 (1,1)+(1,2)&=(2,3),\\
 2(1,1)+(1,2)&=(3,4),
\end{align*}
and the results are not proportional. Therefore the normalized conditional laws of alternative fragments alone do not suffice to combine them; their relative masses or previously known mixing weights are needed.
\end{enumerate}
\end{proposition}
\begin{proof}
\textit{Item~1:} $\Phi_K(\pi)L=\pi KL/(\pi K\mathbf 1)$ and $\Phi_K(\pi)L\mathbf 1=\pi KL\mathbf 1/(\pi K\mathbf 1)>0$; the quotient equals $\pi KL/(\pi KL\mathbf 1)=\Phi_{KL}(\pi)$.

\textit{Item~2:} $(\lambda\pi)K=\lambda(\pi K)$, and the normalization cancels the factor.

\textit{Item~3} is verified directly.
\end{proof}
This is standard Bayesian filtering and composition of kernels; what is essential is the incompleteness of the fragment and the external context. For one fixed context, the scale of the whole block is not observable: the normalization cancels it.

Each constructor of the algebra of language acts on the joint masses of its arguments by the same linear formula: the mass of each tuple of arguments is transferred to the value of the constructor on this tuple.

\begin{definition}[Deterministic kernel]\label{p01:d23}
Let $f:A_1\times\cdots\times A_k\rightharpoonup B$ be a typed partial constructor on finite carriers, and let $f^+$ be its strict totalization with the value $\bot$ outside the domain of definition. The \emph{deterministic kernel} of the constructor and its \emph{action on masses} are given by the formulas
\begin{align*}
 K_f(b;a)&=\mathbf 1\{f^+(a)=b\},\\
 (L_fm)(b)&=\sum_{a\in A_1\times\cdots\times A_k}K_f(b;a)\,m(a),
\end{align*}
where
\begin{itemize}
\item $b\in B\cup\{\bot\}$~--- the value of the result;
\item $a=(a_1,\ldots,a_k)$~--- a tuple of arguments;
\item $m$~--- a joint nonnegative mass on tuples of arguments, including a point mass.
\end{itemize}
\end{definition}

\begin{example}
Let $A=\{a_1,a_2\}$, and let a unary constructor $f$ be defined only at $a_1$ and take the value $b$ there. Then $(L_fm)(b)=m(a_1)$ and $(L_fm)(\bot)=m(a_2)$: the mass of the inadmissible argument passes to the value $\bot$.
\end{example}

\begin{proposition}[Linear form of constructors]\label{p01:t32}
\begin{enumerate}
\item For the point mass $e_a$ of a tuple $a$, $L_fe_a=e_{f^+(a)}$ holds.
\item The mass is preserved: $\sum_{b\in B\cup\{\bot\}}(L_fm)(b)=\sum_a m(a)$.
\item In the Boolean variant, where the sum is replaced by a disjunction and the product by a conjunction, $L_f$ maps the indicator of a set of tuples $D$ to the indicator of the set $f[D\cap\operatorname{Dom}(f)]$, to which $\bot$ is added if $D\not\subseteq\operatorname{Dom}(f)$; for $D$ from Definition~\ref{p01:d03} this is the set $B$ of instances of the composition of patterns.
\item For unary constructors $f:A\rightharpoonup B$ and $g:B\rightharpoonup C$ extended to $\bot$ strictly, $L_gL_f=L_{g^+\circ f^+}$. For a multiary composition, the same formula is applied to the joint interface and the graph of the composite operation.
\item For independent operands $m=\bigotimes_i m_i$
\[
 (L_fm)(b)=\sum_{a:\,f^+(a)=b}\ \prod_i m_i(a_i)
\]
--- a special case of Proposition~\ref{p01:t30} with the constructor factor $F=K_f$.
\end{enumerate}
\end{proposition}
\begin{proof}
Each column of the matrix $K_f$ has exactly one unit, in the row $f^+(a)$; hence items~1 and~2. \textit{Item~3:} the disjunction over $a\in D$ of the quantities $\mathbf 1\{f^+(a)=b\}$ equals one exactly when $b=f^+(a)$ for some $a\in D$. \textit{Item~4:}
\[
 (L_gL_fm)(c)=\sum_a\Bigl(\sum_b\mathbf 1\{g^+(b)=c\}\,\mathbf 1\{f^+(a)=b\}\Bigr)m(a)=\sum_a\mathbf 1\{g^+(f^+(a))=c\}\,m(a).
\]
\textit{Item~5} is a substitution of the product into the definition.
\end{proof}
This is the standard linear notation for the image of a distribution; the formula covers every declared operation of the algebra of language, including operations on schemes over their given domain. The joint mass of dependent operands cannot be replaced by the product of marginals (Definition~\ref{p01:d20}). For a random constructor, a nonnegative stochastic kernel is taken instead of the deterministic kernel. If an external contract requires a conditional law on admissible alternatives, the relative mass of admissibility is preserved until normalization.

We assemble the operations on masses into a partial algebra with observations in order to apply the contextual congruence to it.

\begin{definition}[Mass algebra]\label{p01:d24}
Let $\mathfrak S$ be a family of finite sets, called \emph{interface types}. The carrier of type $S\in\mathfrak S$ is the set of nonnegative masses $\mathbb R_{\ge0}^S$. The signature of the \emph{mass algebra} consists of operations of the following kinds:
\begin{itemize}
\item application of a kernel $m\mapsto mK$ for a nonnegative matrix $K:S\times T\to\mathbb R_{\ge0}$; this includes the kernels of fragments and the deterministic kernels of constructors;
\item multiplication by a likelihood $m\mapsto m\odot e$ for $e\in\mathbb R_{\ge0}^S$, where $\odot$ is the coordinatewise product;
\item multilinear composition $(m_A,m_B)\mapsto m_C$, where
\[
 m_C(t)=\sum_{i,j}L(t,i,j)\,m_A(i)\,m_B(j)
\]
with nonnegative $L$;
\item the sum of alternatives $(m_1,m_2)\mapsto m_1+m_2$ on one type.
\end{itemize}
The observation of type $S$ is the normalized law
\[
 O_S(m)=\frac{m}{\sum_{s\in S}m(s)}\quad(m\ne0),\qquad O_S(0)=\ast,
\]
where $\ast$ is a separate value: a zero mass is observed as impossibility. A \emph{subsignature} is declared, that is, a set of operations that are available as contexts.
\end{definition}
All operations are total, so, for contexts whose constants are all masses, Definition~\ref{p01:d08}, Theorems~\ref{p01:t06}, \ref{p01:t19}, \ref{p01:t24}, and Proposition~\ref{p01:t25} apply to the mass algebra without change. The depth bound of Theorem~\ref{p01:t23} and item~3 of Theorem~\ref{p01:t24} require finite carriers and do not directly apply to the mass algebra. The contextual equivalence depends on the declared subsignature and constants; for a restricted set of constants it may fail to be a congruence.

Which masses are indistinguishable depends on whether the sum of alternatives is available: without it the scale of a mass is not observable, with it the scale is observable.

\begin{theorem}[Congruence of the mass algebra]\label{p01:t33}
Let $\approx$ be the contextual equivalence of the mass algebra with a declared subsignature and constants.
\begin{enumerate}
\item If every operation of the subsignature is positively homogeneous of degree one in each argument~--- as are the application of a kernel, the multiplication by a likelihood, and the multilinear composition~--- then $m\approx m'$ if and only if $m'=\lambda m$ for some $\lambda>0$ or $m=m'=0$.
\item If the subsignature contains the sum of alternatives on a type $S$ with $|S|\ge2$, and among the constants of type $S$ there is a mass $n$ linearly independent of a nonzero mass $m$, then $m\not\approx\lambda m$ for every $\lambda>0$, $\lambda\ne1$. If, in addition, all masses of type $S$ are constants, then $\approx$ on this type is equality.
\end{enumerate}
\end{theorem}
\begin{proof}
\textit{Item~1.} A context with one hole, composed of homogeneous operations, satisfies $C[\lambda m]=\lambda C[m]$: by induction on depth, since each operation is positively homogeneous in the argument with the hole and the constants do not change. Since $O(\lambda y)=O(y)$ for $\lambda>0$, including $O(0)=\ast$, proportional masses are indistinguishable. Conversely, the identity context gives $O(m)=O(m')$: for $m\ne0$ this means $m'\ne0$ and $m'=(|m'|/|m|)\,m$, where $|m|=\sum_sm(s)$, and for $m=0$ it means $m'=0$.

\textit{Item~2.} Consider the context $E[-]=-+n$. The mass $n$ is nonzero, and the sums $m+n$ and $\lambda m+n$ are nonzero, since all coordinates are nonnegative. If $O(m+n)=O(\lambda m+n)$, then $\lambda m+n=\nu(m+n)$ with $\nu=|\lambda m+n|/|m+n|>0$, that is, $(\lambda-\nu)m+(1-\nu)n=0$. The masses $m$ and $n$ are linearly independent, so $\nu=1$ and $\lambda=1$. Let all masses be constants and $|S|\ge2$. Two distinct masses that are not proportional to each other are distinguished by the identity context. If, however, $m'=\lambda m$ with $m\ne0$ and $\lambda\ne1$, then there is a point mass $e_s$ linearly independent of $m$, and the first part of the item gives $m\not\approx m'$.
\end{proof}
The projective object of Proposition~\ref{p01:t31} is exactly the class of Theorem~\ref{p01:t06} for sequential homogeneous operations alone. The sum of alternatives makes the scale observable, and the normalized law of a branch becomes insufficient; the example of item~3 of Proposition~\ref{p01:t31} is the context of item~2.

\begin{corollary}[Invariance of the composition of masses on the quotient]\label{p01:t34}
Suppose that all masses serve as constants of contexts and that a system of contexts $\mathcal K$ of the mass algebra satisfies the criterion of Theorem~\ref{p01:t24}.
\begin{enumerate}
\item The equivalence $\approx^{\mathcal K}$, computed only from the contexts of the system, is preserved by every operation of the declared subsignature. In particular, if a multilinear composition with kernel $L$ belongs to the subsignature, then $m_A\approx^{\mathcal K}m'_A$ and $m_B\approx^{\mathcal K}m'_B$ imply
\[
 \sum_{i,j}L(\cdot,i,j)\,m_A(i)\,m_B(j)\ \approx^{\mathcal K}\ \sum_{i,j}L(\cdot,i,j)\,m'_A(i)\,m'_B(j).
\]
\item The class of the result depends only on the classes of the operands, and the operations are well defined on the quotient of the mass algebra by $\approx^{\mathcal K}$.
\end{enumerate}
\end{corollary}
\begin{proof}
By Theorem~\ref{p01:t24}, $\approx^{\mathcal K}=\approx$, and by Theorem~\ref{p01:t06} the relation $\approx$ is a congruence: equivalent operands give equivalent results. This is item~1, and item~2 is its reformulation for classes.
\end{proof}
If a shared hidden role links the operands, their joint mass $m_{AB}(i,j)$ is preserved on the interface and replaces the product; each factor of the language enters exactly once (Proposition~\ref{p01:t30}).

\subsection{Identification and the Predictive Factor}
\label{p01:ident}
The operator of an unfinished fragment is observed only through normalized predictions. This subsection establishes when these predictions determine the operator and how many contexts are needed for this (Theorem~\ref{p01:t35}). Then the predictive factor of a prefix is introduced: the tuple of its continuation laws in all text contexts (Definition~\ref{p01:d25}). Its universal property (Proposition~\ref{p01:t36}), the relationship of three equivalences of prefixes (Proposition~\ref{p01:t37}), and the linear identifiability of the joint distribution from the laws of contexts (Proposition~\ref{p01:t38}) are proved.

From the normalized answers of an operator to input distributions, the common scale of the kernel cannot be recovered. The following theorem describes what is recovered and how many probes suffice for this.

\begin{theorem}[Identification of the fragment operator]\label{p01:t35}
Let $K,L:S\times T\to\mathbb R_{\ge0}$ be kernels with positive row sums, $|S|=n$, and $T$ finite.
\begin{enumerate}
\item $\Phi_K(\pi)=\Phi_L(\pi)$ for all distributions $\pi$ on $S$ if and only if either $K=\lambda L$ for some $\lambda>0$, or all normalized rows of both kernels coincide with one distribution $r$ on $T$; in the second case the row sums are not identified.
\item Let $u$ be a strictly positive distribution on $S$, let $0<\eta<1$, and let
\[
 \pi_i=(1-\eta)\delta_i+\eta u,\qquad i=1,\ldots,n,
\]
where $\delta_i$ is a point distribution. If $\Phi_K=\Phi_L$ at the $n(n+1)/2$ points $\pi_i$ and $(\pi_i+\pi_j)/2$, $i<j$, then $\Phi_K=\Phi_L$ on all distributions.
\item If the midpoints are allowed to be chosen after the answers on the basis distributions $\pi_i$ have been obtained, then at most $2n-1$ probes suffice to check the equality of the operators.
\end{enumerate}
\end{theorem}
The proof is given in Appendix~\ref{app:p01:t35}. The input distributions of items~2 and~3 are contexts with known input expectations. In item~3 the choice of contexts depends on the answers already observed; the bound does not refer to a system fixed in advance.

Whether such contexts are admissible in a given language, and whether the observations of the output distinguish the required distributions on $T$, is a property of the law of language, which is verified separately. If only a part of the contexts is available, the identifiability theorem asserts nothing.

For a degenerate kernel in which all normalized rows are equal, the relative masses of the rows are recovered by an additional observation of the likelihood of the fragment itself: the ratios $\pi_iK\mathbf 1/\pi_{\mathrm{ref}}K\mathbf 1$ over the basis $\pi_1,\ldots,\pi_n$ determine the vector of row sums up to a common factor. This is essential for Theorem~\ref{p01:t33} in the subsequent joining of alternatives. The connection with observable operators \cite{p01-jaeger2000} and with the Hankel matrices of weighted automata \cite{p01-carlyle1971,p01-fliess1974} is known; priority is not claimed.

The continuation laws in all text contexts determine everything that the language allows one to predict about the future of a prefix.

\begin{definition}[Predictive factor]\label{p01:d25}
Let $X$ be a finite set of prefixes with positive masses, and let $\mathcal C$ be a finite family of text contexts admissible for $X$. The \emph{predictive factor} of a prefix $x\in X$ is the tuple of its contextual continuation laws:
\[
 \mathsf S(x)=\bigl(p^c_x\bigr)_{c\in\mathcal C}.
\]
Here $p^c_x$ is the contextual continuation law of the prefix $x$ in the context $c$ (Definition~\ref{p01:d18}).
\end{definition}

\begin{example}
If the family $\mathcal C$ consists of one empty context, then the predictive factor of the prefix $x$ is its continuation law $P_x$.
\end{example}

\begin{proposition}[Universal property of the predictive factor]\label{p01:t36}
Let $h:X\to H$ be an arbitrary map.
\begin{enumerate}
\item All contextual laws are determined by the value of $h$, that is, $p^c_x=G(h(x),c)$ for some $G$, if and only if $\ker h\subseteq\ker\mathsf S$. Equivalently, there exists a unique $g:\operatorname{im}h\to\operatorname{im}\mathsf S$ with $\mathsf S=g\circ h$.
\item For such $h$, $|\operatorname{im}\mathsf S|\le|\operatorname{im}h|$ holds.
\item For such $h$ and any probability $\rho$ on $X$, the entropies satisfy the inequality
\[
 H_\rho(\mathsf S(X))\le H_\rho(h(X)),
\]
and equality is attained if and only if $h$ and $\mathsf S$ correspond to each other one-to-one on the support of $\rho$.
\end{enumerate}
The factor $\mathsf S$ itself determines all contextual laws, so it is the smallest representation of prefixes with this property.
\end{proposition}
\begin{proof}
\textit{Item~1} is proved as Theorem~\ref{p01:t19}: if the laws are determined by $h$, equal values of $h$ give equal $\mathsf S$; conversely, the inclusion of kernels makes $g(h(x))=\mathsf S(x)$ well defined, and $G(\eta,c)$ is the component $c$ of the tuple $g(\eta)$.

\textit{Item~2} follows from the surjectivity of $g$ onto $\operatorname{im}\mathsf S$.

\textit{Item~3:} $\mathsf S(X)=g(h(X))$, so $H(h(X))=H(\mathsf S(X))+H(h(X)\mid\mathsf S(X))$, and the second summand is nonnegative; it equals zero exactly when $h(X)$ is determined by $\mathsf S(X)$ on the support of $\rho$.
\end{proof}
The predictive factor is a quotient with respect to all declared contexts, not an internal semantic label. For stationary processes, the same identification of histories with the same law of the future defines the causal states of computational mechanics, and their minimality among predictively sufficient representations is proved in \cite{p03-shalizi2001}; item~3 is an analogue of this minimality for a finite family of text contexts. The representation of a state by predictions of future tests is also known in the theory of predictive state representations \cite[Sect.~1--2]{p06-littman2001}. Minimality of a conditional predictive state is studied in a more general measurable setting by Wang and Dai \cite[Sect.~II, Theorem~1]{g10-wang-dai2026}. Here a finite family of contextual laws is considered.

This factor does not guarantee strict compression: if all prefixes differ in their laws, $\mathsf S$ is in one-to-one correspondence with $X$.

Prefixes can be identified in three ways: by the attribute of the parse, by the contextual congruence of its content, and by the continuation laws. The following proposition establishes how these identifications are related.

\begin{proposition}[Order of the three equivalences]\label{p01:t37}
Suppose that each prefix $x\in X$ is assigned a declared content $\mathbf s(x)\in C_q$, and let $\mathcal C$ be an admissible family of text contexts. Define
\begin{align*}
 x\equiv_{\mathrm{attr}}x'&\iff \mathbf s(x)=\mathbf s(x') &&\text{--- equality of the attribute},\\
 x\equiv_{\mathrm{ctx}}x'&\iff \mathbf s(x)\approx_q\mathbf s(x') &&\text{--- contextual congruence},\\
 x\equiv_{\mathrm{law}}x'&\iff \mathsf S(x)=\mathsf S(x') &&\text{--- equality of continuation laws}.
\end{align*}
\begin{enumerate}
\item $\equiv_{\mathrm{attr}}\subseteq\equiv_{\mathrm{ctx}}$.
\item If the contextual laws depend on the prefix only through the class of its content, that is, $p^c_x=G([\mathbf s(x)],c)$, then $\equiv_{\mathrm{ctx}}\subseteq\equiv_{\mathrm{law}}$.
\item If for each context $C$ of a sufficient system $\mathcal K_q$ (Definition~\ref{p01:d15}) there exist a text context $c_C\in\mathcal C$ and a map $\Gamma_C$ with $O(C[\mathbf s(x)])=\Gamma_C(p^{c_C}_x)$ for all $x\in X$, then $\equiv_{\mathrm{law}}\subseteq\equiv_{\mathrm{ctx}}$.
\item Without the conditions of items~2 and~3, the relations $\equiv_{\mathrm{ctx}}$ and $\equiv_{\mathrm{law}}$ are in general incomparable, and even $\equiv_{\mathrm{attr}}\not\subseteq\equiv_{\mathrm{law}}$.
\end{enumerate}
\end{proposition}
\begin{proof}
\textit{Items~1 and~2} are obvious.

\textit{Item~3:} equal laws give equal observations in all contexts of a sufficient system, that is, $\mathbf s(x)\approx^{\mathcal K}\mathbf s(x')$, and this is $\approx$ by the definition of sufficiency.

\textit{Item~4:} the two-contrast law with an alias (Definition~\ref{p01:witness:alias-law}) gives propositions with one attribute and different continuation laws (Proposition~\ref{p01:t49}). Conversely, if in a language two distinct names $a\ne b$ are distinguished by an algebraic context, while after the prefixes $n_a$ and $n_b$ the text ends with the symbol $\mathrm{EOS}$ with probability one, then the continuation laws are equal for inequivalent contents.
\end{proof}
For an ambiguous prefix, the joint distribution $R(x)$ is taken instead of a single content, and the same arguments apply to its classes in the mass algebra.

The condition of item~3 requires the language to express the observations of a sufficient system of algebraic contexts on each manifestation from $X$. It is stronger than the pairwise demand of classes from Definition~\ref{p01:d29}, which will be introduced below. Functional completeness there ensures observability of the declared results of constructors, but by itself does not guarantee the condition of item~3 for each manifestation.

If the contextual laws are linear images of the same joint distribution, a linear inverse problem arises. The following proposition gives a condition for its stability.

\begin{proposition}[Linear identifiability of the joint distribution]\label{p01:t38}
Suppose that for each $c\in\mathcal C$ a column-stochastic matrix $K_c$ of size $m\times|\mathcal S|$ is given and
\[
 p^c_x=K_cR(x)\qquad(x\in X,\ c\in\mathcal C).
\]
Here the law $p^c_x$ is identified with the vector of its values on $m$ fixed complete continuations. Let $\nu$ be a probability on $\mathcal C$ with $\nu(c)>0$, and let
\begin{align*}
 \mathsf K&:v\mapsto(K_cv)_{c\in\mathcal C} &&\text{--- the map into $L^2(\nu;\mathbb R^m)$},\\
 V&=\operatorname{span}\{R(x)-R_0:x\in X\} &&\text{--- the space of deviations},\\
 \sigma&=\min\{\|\mathsf Kv\|:v\in V,\ \|v\|_2=1\} &&\text{--- the smallest singular value of $\mathsf K$ on $V$},
\end{align*}
where $R_0$ is a fixed distribution on $\mathcal S$, $V\ne0$, and the norm in $L^2(\nu;\mathbb R^m)$ is $\|(z_c)_c\|^2=\sum_c\nu(c)\|z_c\|_2^2$. If $\sigma>0$, then for each $x\in X$ and each tuple $q=(q^c)_{c\in\mathcal C}$ the vectors
\[
 \hat R=R_0+(\mathsf K|_V)^+\bigl(q-\mathsf KR_0\bigr)
\]
satisfy
\[
 \|\hat R-R(x)\|_2\le\frac{\|q-\mathsf KR(x)\|}{\sigma},
\]
where $(\mathsf K|_V)^+$ is the Moore--Penrose pseudoinverse map. In particular, for $q=\mathsf S(x)$ we obtain $\hat R=R(x)$.
\end{proposition}
\begin{proof}
Since $\sigma>0$, the map $\mathsf K|_V$ is injective, and $(\mathsf K|_V)^+$ is its left inverse with norm $1/\sigma$. The vector $R(x)-R_0$ lies in $V$, so $(\mathsf K|_V)^+\mathsf K(R(x)-R_0)=R(x)-R_0$, and
\[
 \hat R-R(x)=(\mathsf K|_V)^+\bigl(q-\mathsf KR_0\bigr)-(\mathsf K|_V)^+\mathsf K\bigl(R(x)-R_0\bigr)=(\mathsf K|_V)^+\bigl(q-\mathsf KR(x)\bigr).
\]
It remains to estimate the norm.
\end{proof}
The Euclidean projection of $\hat R$ onto the simplex does not increase the error, since the projection onto a convex set containing $R(x)$ does not expand distances. If $\mathsf K$ is degenerate on $V$, only the distinguishable quotient is identified.

The linearity condition requires that the same weight vector $R(x)$ be preserved in all contexts. If the context $c$ is an observable continuation, and the outcome is conditionally independent of the prefix given the hidden configuration and the context, then the law has the form
\[
 p^c_x(y)=\sum_s K_c(y\mid s)\,R(xc)(s).
\]
Here $R(xc)$ is the distribution of the same hidden configuration after the observation of $c$. In general it differs from $R(x)$. The condition of the proposition holds, for example, if the observation $c$ does not change these weights or if the context is assigned externally without selection of hidden configurations. The difference between the assignment of an action and conditioning on an observation is essential also in the theory of predictive state representations \cite[Sect.~1--2]{p06-littman2001}.

\subsection{Recognition of an Incomplete Pattern}
\label{p01:recognition}
The type of a pattern can be recognized from its incomplete manifestation before its roles are filled. This subsection introduces the posterior distribution (Definition~\ref{p01:d26}) and distinguishes recognition from filling (Remark~\ref{p01:fill}). Theorem~\ref{p01:t39} proves the monotonicity of the unnormalized masses, the nesting of their supports, and the decomposition of the law of the future by types. Then the stability of early recognition under further filling (Theorem~\ref{p01:t40}), a geometric criterion of recognition by observable tests (Proposition~\ref{p01:t41}), and the lemma on late contrast (Lemma~\ref{p01:t42}) are proved.

Reading the beginning of a text, we do not yet know which pattern is realized in it and what will fill its roles. The uncertainty is described by the residual mass: the probability of the realizations that agree with the prefix read and have the given type and the given filling.

\begin{definition}[Posterior distribution]\label{p01:d26}
Suppose that in a finite probabilistic language (Definition~\ref{p01:d17}) each realization $\omega$ carries a distinguished occurrence of a pattern with the type $p(\omega)\in\mathcal P$ and a compatible assignment of roles $a(\omega)\in\mathcal A_{p(\omega)}$. An assignment of roles is also called a \emph{filling}. For a prefix $x$ with $P(x)>0$ define
\begin{align*}
 M_x(p,a)&=\mu\{\omega\in\Omega_x:p(\omega)=p,\ a(\omega)=a\} &&\text{--- the residual mass},\\
 \Pi(x)&=\{p:\ M_x(p,a)>0\ \text{for some}\ a\} &&\text{--- the possible types},\\
 A_p(x)&=\{a:\ M_x(p,a)>0\} &&\text{--- the still admissible fillings},\\
 r_x(p)&=\frac{1}{P(x)}\sum_aM_x(p,a) &&\text{--- the posterior probability of the type},\\
 \mu^p_x&=\mu\bigl(\cdot\mid\Omega_x\cap\{p(\omega)=p\}\bigr) &&\text{--- the conditional law given the type $p$}.
\end{align*}
Here $\mathcal P$ is the set of types of patterns, and $\mathcal A_p$ is the set of fillings of the type $p$. The conditional law $\mu^p_x$ is defined for $r_x(p)>0$.
A type $p$ is \emph{exactly recognized} at the prefix $x$ if $\Pi(x)=\{p\}$, and \emph{recognized with reliability} $1-\varepsilon$ if $r_x(p)\ge1-\varepsilon$.
\end{definition}

\begin{example}
Suppose that after a prefix $x$ only the realizations of the type $p$ with three different fillings have positive mass. Then $\Pi(x)=\{p\}$, the type $p$ is exactly recognized, and the set $A_p(x)$ consists of three fillings.
\end{example}

\begin{remark}[Recognition and filling]\label{p01:fill}
Recognition of a type and filling of its roles are different processes: the set $\Pi(x)$ and the sets $A_p(x)$ are different projections of the residual mass. A recognized type restricts the admissible roles of the future text and the probabilistic regularities of their filling through $A_p(x)$ and $\mu^p_x$. A type may be known exactly while many fillings remain: in the speech class of Subsection~\ref{p01:witness}, after the prefix ``some of'' the expected proposition has a long direct or inverse form, and its roles are not yet filled.

The fragment operator of Subsection~\ref{p01:masses} is a functional manifestation of the recognized pattern, not a replacement of the notion of a pattern; the identity of a pattern may be preserved when the concrete content changes. The stability of a type and the preservation of the identity of a concrete occurrence are distinguished. One cannot claim that a type is always unambiguous, is never revised, or that a recognized pattern is already the unique concrete content.
\end{remark}

Reading a text only discards the realizations that are incompatible with what has been read, and does not transfer mass between types. The main properties of the posterior distribution follow from this.

\begin{theorem}[Posterior distribution]\label{p01:t39}
Let $x$ and $xy$ be prefixes with positive masses, and let $Y_{\mathrm{fut}}$ be the remainder of the text after $x$.
\begin{enumerate}
\item $\Omega_{xy}\subseteq\Omega_x$, $M_{xy}\le M_x$ pointwise, $\Pi(xy)\subseteq\Pi(x)$, and $A_p(xy)\subseteq A_p(x)$. An exactly recognized type is preserved on all continuations of positive mass, while the set of fillings may strictly decrease. The same holds for a coarse type $h(p)$, where $h$ is a map of types to coarser classes, and for a class of content by Theorem~\ref{p01:t06}.
\item The law of the future is a mixture over types:
\[
 P\bigl(Y_{\mathrm{fut}}\in B\mid\Omega_x\bigr)=\sum_pr_x(p)\,\mu^p_x(Y_{\mathrm{fut}}\in B).
\]
\item The refinement is diagonal: $\mu(\cdot\mid\Omega_{xy})$ is the restriction of $\mu(\cdot\mid\Omega_x)$ to $\Omega_{xy}$ with normalization, it does not transfer mass between fixed types, and
\[
 r_{xy}(p)=\frac{r_x(p)\,\mu^p_x(\Omega_{xy})}{\sum_{p'}r_x(p')\,\mu^{p'}_x(\Omega_{xy})}.
\]
\item If $r_x(p)\ge1-\varepsilon$, then
\[
 \operatorname{TV}\Bigl(P(Y_{\mathrm{fut}}\in\cdot\mid\Omega_x),\ \mu^p_x(Y_{\mathrm{fut}}\in\cdot)\Bigr)\le\varepsilon ,
\]
where $\operatorname{TV}$ is the total variation distance.
\end{enumerate}
\end{theorem}
\begin{proof}
\textit{Item~1:} a text beginning with $xy$ begins with $x$; the mass of a subset does not exceed the mass of the set, and the projections of smaller sets are smaller. For a coarse type $h(p)$ and a class of content, the projections are taken through the maps $h$ and $\mathbf s\mapsto[\mathbf s]$.

\textit{Item~2} is the formula of total probability over types.

\textit{Item~3} is the Bayes formula: $\mu(\omega\mid\Omega_{xy})=\mu(\omega)\mathbf 1_{\Omega_{xy}}(\omega)/\mu(\Omega_{xy})$, and the type of a realization does not change.

\textit{Item~4:} by item~2 the law of the future equals $rQ_p+(1-r)Q'$, where $r=r_x(p)$, $Q_p$ is the law given the type $p$, and $Q'$ is the mixture of the remaining types. Therefore the total variation distance to $Q_p$ equals $(1-r)\operatorname{TV}(Q',Q_p)\le1-r\le\varepsilon$.
\end{proof}
The separate normalized components $\mu^p_x$ without the weights $r_x(p)$ are insufficient for mixing alternatives (Proposition~\ref{p01:t31}). A high probability of a type does not prove logical unambiguity. Refinement of an observation is consistent with specialization (Definition~\ref{p01:spec}), but a specialization of the semantic filling does not necessarily coincide with the addition of symbols. Item~4 is the exact meaning of the statement that an already recognized pattern restricts future manifestations.

Early recognition is stable: with high probability it will not be lost over the entire remaining segment of the text.

\begin{theorem}[Stability of early recognition]\label{p01:t40}
Let $B\subseteq\Omega$ be the event ``the distinguished occurrence has the declared type or class of types'', let $x$ be a prefix of length $k$ with $P(x)>0$, and let
\[
 r_k=\mu(B\mid\Omega_x)\ge1-\varepsilon .
\]
For a realization $\omega\in\Omega_x$ and $t\ge k$, denote by $r_t(\omega)=\mu(B\mid\Omega_{x_t(\omega)})$ the posterior probability of the event after the first $t$ symbols $x_t(\omega)$ of its text; after the symbol $\mathrm{EOS}$ the text is padded with blank symbols. Then for each $\delta>0$, where $N$ is the length bound of texts from Definition~\ref{p01:d17},
\[
 \mu\bigl(\exists t\in[k,N]:\ r_t\le1-\delta\ \bigm|\ \Omega_x\bigr)\le\frac{\varepsilon}{\delta}.
\]
\end{theorem}
\begin{proof}
Consider on $\Omega_x$ the measure $\mu(\cdot\mid\Omega_x)$ and the quantities $M_t=1-r_t$, $t=k,\ldots,N$. The quantity $M_t$ is the conditional expectation of the indicator $\mathbf 1_{\Omega\setminus B}$ given the first $t$ symbols, so $M_t=\mathbb E[M_N\mid\mathcal F_t]$, where $\mathcal F_t$ is the partition of $\Omega_x$ by the first $t$ symbols. Let $\tau$ be the first moment $t\in[k,N]$ with $M_t\ge\delta$, and if there is none, $\tau=N$. The event $\{\tau=t\}$ is determined by the first $t$ symbols, so
\[
 \mathbb E[M_\tau]=\sum_{t=k}^N\mathbb E[M_t\mathbf 1\{\tau=t\}]=\sum_{t=k}^N\mathbb E[M_N\mathbf 1\{\tau=t\}]=\mathbb E[M_N]=M_k\le\varepsilon .
\]
On the event $A=\{\exists t\in[k,N]:M_t\ge\delta\}$ we have $M_\tau\ge\delta$, and everywhere $M_\tau\ge0$. Therefore $\delta\,\mu(A\mid\Omega_x)\le\mathbb E[M_\tau]\le\varepsilon$. It remains to note that $r_t\le1-\delta$ is equivalent to $M_t\ge\delta$.
\end{proof}
This is the classical Doob maximal inequality for a nonnegative martingale \cite{p01-doob1953}; novelty is not claimed. Monotonicity of the posterior probability on each realization and independence of the subsequent symbols are not required, and in the presence of new evidence against the original type the posterior probability may change. For $r_k=1$, the quantity $M_t$ equals zero almost surely for all $t\ge k$; this is a probabilistic analogue of item~1 of Theorem~\ref{p01:t39}.

The bound is informative for $\delta>\varepsilon$. For example, for $\varepsilon=0.01$ and $\delta=0.1$ the probability of at least one drop to the level $0.9$ or below is at most $0.1$; this is a statement about probability, not about every continuation. For $\delta=1$, the event $r_t\le0$ means that the posterior probability of the event $B$ has vanished, that is, the declared type has been fully excluded; the probability that this happens anywhere on the segment $[k,N]$ is at most $\varepsilon$. For nested classes of different orders, the inequality is applied to each class separately, and the events are combined by the bound on the sum of probabilities; membership in a refined class implies membership in the superclass, but not conversely.

A recognized type manifests itself in the laws of observable continuation tests, even when the fillings are different.

\begin{proposition}[Geometry of type tests]\label{p01:t41}
Let $B_1,\ldots,B_d$ be events on the not yet read continuation, common to all prefixes under consideration, and let
\begin{align*}
 E^p_x&=\bigl(\mu^p_x(B_j)\bigr)_{j=1}^d &&\text{--- the vector of tests given the type $p$},\\
 E_x&=\bigl(P(B_j\mid\Omega_x)\bigr)_{j=1}^d=\sum_pr_x(p)\,E^p_x &&\text{--- the external forecast of tests}.
\end{align*}
Suppose that for each type $p$ a nonempty compact convex set $C_p\subset[0,1]^d$ is given, containing $E^p_x$ for all prefixes under consideration with $r_x(p)>0$, and that $\operatorname{dist}_\infty(C_p,C_q)\ge\gamma>0$ for $p\ne q$. If $r_x(p)\ge1-\varepsilon$, then
\begin{enumerate}
\item $\operatorname{dist}_\infty(E_x,C_p)\le\varepsilon$;
\item for each $E\in\mathbb R^d$ with $\|E-E_x\|_\infty\le\eta$ and $2(\varepsilon+\eta)<\gamma$, the type $p$ is the unique minimizer of the distance $q\mapsto\operatorname{dist}_\infty(E,C_q)$.
\end{enumerate}
\end{proposition}
\begin{proof}
\textit{Item~1:} $E_x-E^p_x=\sum_{q\ne p}r_x(q)(E^q_x-E^p_x)$, and the coordinates of the vectors lie in $[0,1]$, so for $r_x(p)>0$ we have $\|E_x-E^p_x\|_\infty\le1-r_x(p)\le\varepsilon$, and $E^p_x\in C_p$. If $r_x(p)=0$, then $\varepsilon\ge1$, and the claim holds because $E_x$ and the points of $C_p$ lie in $[0,1]^d$.

\textit{Item~2:} $\operatorname{dist}_\infty(E,C_p)\le\varepsilon+\eta$. For $q\ne p$ and the point $z\in C_p$ nearest to $E$, each point $y\in C_q$ is at distance at least $\gamma$ from $z$, so $\operatorname{dist}_\infty(E,C_q)\ge\gamma-(\varepsilon+\eta)>\varepsilon+\eta$.
\end{proof}
The set $C_p$ can be specified independently as the convex hull of a finite set of predictive laws of pure fillings of the type; convexity is needed because $E^p_x$ is a mixture of the laws of fillings. Separability of all patterns is not assumed: types indistinguishable by these tests are merged into a coarser classification. If $C_p$ and $C_q$ have a common attainable value for pure cases, the type is not determined by these tests. Equality of the test vector for one type is not required: different fillings and different forecasts are admissible.

The difference between the continuation laws of two prefixes is detected in the one-step law on some common history.

\begin{lemma}[Late contrast]\label{p01:t42}
Let $Q$ and $Q'$ be laws on strings of length $H\ge1$ over a common alphabet (after $\mathrm{EOS}$ the strings are padded with blank symbols), let $q(\cdot\mid u)$ and $q'(\cdot\mid u)$ be their one-step conditional laws after a history $u$, and
\[
 D_j(u)=\operatorname{TV}\bigl(q(\cdot\mid u),q'(\cdot\mid u)\bigr),\qquad |u|=j-1,\ Q(u)>0,\ Q'(u)>0 .
\]
Denote by $d_j=\max_uD_j(u)$ the maximal discrepancy at step $j$ over histories of positive probability under both laws. If there are no such histories, put $d_j=0$.
\begin{enumerate}
\item The following inequalities hold:
\[
 \operatorname{TV}(Q,Q')
 \le 1-\prod_{j=1}^H(1-d_j)
 \le \sum_{j=1}^Hd_j
 \le H\max_j d_j.
\]
\item If $\operatorname{TV}(Q,Q')\ge d>0$, then there exist $j\le H$ and a common reachable history $u$ of length $j-1$ for which
\[
 D_j(u)\ge 1-(1-d)^{1/H}\ge d/H.
\]
\item If $q(\cdot\mid\varnothing)=q'(\cdot\mid\varnothing)$ and $H>1$, then in the bound of item~2 $H$ can be replaced by $H-1$ and $j\ge2$ can be chosen.
\end{enumerate}
For $d=0$ the existence of a corresponding common history follows from the coincidence of the empty history, and in the case of item~3 from the coincidence of the first conditional law.
\end{lemma}
A multiplicative bound for perturbations of conditional laws is known in a more general setting \cite[Theorem~2, formula~(2.2)]{p01-abate2014}. Appendix~\ref{app:p01:t42} gives a finite version of the proof that uses only common reachable histories. Applied to the continuation laws $P_x$ and $P_{x'}$ of two prefixes, the lemma shows that coincidence of the laws of the next symbol does not mean coincidence of the complete continuation laws: the difference may appear only at a later step, and then it appears on a common reachable history.

\subsection{Prefix Probabilities and the Semantic Hierarchy}
\label{p01:ladder}
One semantic unit is used in different units of higher order. To describe such use in the law of language, this subsection introduces prefix probabilities, the embedding multiplicity, and the conditional variants of all levels of one term graph, and then the interpretation of a complete string. First, the probability of a prefix is defined and the additivity of probabilities is proved (Definition~\ref{p01:ya1}, Lemma~\ref{p01:ya2}). Then a hierarchy of nested units is distinguished in the term graph, and the embedding multiplicity is defined --- the number of distinct units of the next level into which a given unit enters (Definition~\ref{p01:ya3}, Lemma~\ref{p01:ya4}). Next, the probabilistic variants of each level for a given prefix are defined, and it is proved how they are refined when the text is lengthened and when passing to the next level (Definition~\ref{p01:ladder-variants}, Lemmas~\ref{p01:ya5} and~\ref{p01:ya6}). At the end, the interpretation of a complete string is defined, which is needed to compare the law of language with the law of prediction (Definition~\ref{p01:ladder-interpretation}).

The probability of a prefix as the sum of the probabilities of all texts with this prefix, its computation from compatible parses, and the conditional probability of the next word as the ratio of the probabilities of two prefixes are known in the theory of probabilistic context-free grammars, where a prefix is called a beginning \cite[Sect.~1]{ltint-ladder-jelinek1991}, \cite[Sect.~1 and Definition~1(d) in Sect.~4.1]{ltint-ladder-stolcke1995}. Repeated nested structures with the frequencies of their occurrence in a corpus are used in Data-Oriented Parsing \cite{ltint-ladder-bod1992}. Definitions~\ref{p01:ya1}, \ref{p01:ya3}, \ref{p01:ladder-variants} and Lemmas~\ref{p01:ya2}, \ref{p01:ya4}, \ref{p01:ya5}, \ref{p01:ya6} below apply elementary laws of finite probability to the accepted term graph of patterns; novelty of these laws is not claimed.

A pattern of language is a recurring scheme. On the space of realizations of Definition~\ref{p01:d17}, its mass is the probability of the presence of an occurrence. If all occurrences are counted, recurrence is measured by the expectation of their number. Even a scheme with a single possible instance may recur many times. For a fixed labeled occurrence, the mass of its type is determined by the measure of the corresponding event.

\begin{definition}[Probability of a prefix]\label{p01:ya1}
The \emph{probability} of a prefix $x$ not containing $\mathrm{EOS}$ is the mass of its cylinder (Definition~\ref{p01:d18}):
\[
 P(x)=\mu(\Omega_x).
\]
The words ``beginning'' and ``prefix'' are synonymous; the empty prefix is admitted.
\end{definition}
In a corpus of $M$ independent texts, the expected number of texts with such a prefix equals $MP(x)$, by linearity of expectation of a sum of indicators.

The probability of a prefix is the sum of the probabilities of its continuations.

\begin{lemma}[Additivity of probabilities]\label{p01:ya2}
Let $x$ be a prefix of positive mass without $\mathrm{EOS}$, and let $w$ be a continuation of it.
\begin{enumerate}
\item $P(x)=\sum_{a\in\Sigma} P(xa)$.
\item $P(xw)\le P(x)$.
\item If a finite family of continuations $w_1,\ldots,w_n$ defines a partition of $\Omega_x$ into the cylinders $\Omega_{xw_1},\ldots,\Omega_{xw_n}$, then $P(x)=\sum_{i=1}^nP(xw_i)$.
\end{enumerate}
\end{lemma}
\begin{proof}
\textit{Item~1.} By Definition~\ref{p01:d17}, a text ends with the symbol $\mathrm{EOS}$ no later than length $N$, so each prefix of positive mass without $\mathrm{EOS}$ has a next symbol. Its cylinder is the disjoint union of the cylinders of the next symbols. Prefixes outside the support are assigned zero mass.

\textit{Items~2 and~3} follow from monotonicity and additivity of the measure: $\Omega_{xw}\subseteq\Omega_x$, and the cylinders of a partition are disjoint.
\end{proof}

One and the same unit may enter several distinct units of higher order. In contrast to counting subtrees in a corpus \cite{ltint-ladder-bod1992}, the following definition fixes a labeled chain of occurrences in the term graph and counts the number of its refinements of positive mass. The difference between the number of occurrences of a unit and the number of distinct units containing it is known in usage-based linguistics as the difference between token and type frequency: the type frequency of a unit is the number of distinct types, usually words, in which it occurs, and for a word stem it is called the size of the morphological family \cite[Sect.~1]{ltint-ladder-kapatsinski2023}. The embedding multiplicity is a count of the same kind, defined not over a corpus but by the measure of the language and for an accumulated unit of the hierarchy.

\begin{definition}[Semantic hierarchy and embedding multiplicity]\label{p01:ya3}
In each realization $\omega$ under consideration, choose in the term graph (Definitions~\ref{p01:d06},~\ref{p01:d13}) a chain of occurrences
\[
 v_1(\omega)\prec\cdots\prec v_L(\omega),
\]
in which each preceding occurrence is a constituent of the next one, directly or through intermediate nodes. The chosen chain is called a \emph{semantic hierarchy}, and the number $k$ of an occurrence in it is its \emph{level}. Let $T_k$ denote the type of the $k$-th occurrence, including, if necessary, the class of content. Put
\begin{align*}
 E_k&=(T_1,\ldots,T_k) &&\text{--- the accumulated unit of level $k$},\\
 m_k(\tau)&=\mu\{E_k=\tau\} &&\text{--- the mass of the unit $\tau$},\\
 K_k(\tau)&=\#\{t:\ m_{k+1}(\tau,t)>0\} &&\text{--- the embedding multiplicity of the unit $\tau$ for $k<L$}.
\end{align*}
Here
\begin{itemize}
\item $L$~--- the number of levels of the hierarchy;
\item $v_k(\omega)$~--- the occurrence of level $k$ in the realization $\omega$;
\item $\prec$~--- the relation ``is a constituent of'' in the term graph;
\item $\tau$~--- the value of the unit $E_k$, that is, the tuple of types of the first $k$ occurrences;
\item $t$~--- the type of the occurrence of level $k+1$;
\item $(\tau,t)$~--- the value of the unit $E_{k+1}$ extending $\tau$ by the type $t$; it is called the \emph{upper refinement} of the unit $\tau$, and the unit $\tau$ with respect to it is called \emph{lower}.
\end{itemize}
The \emph{accumulated unit} $E_k$ is a joint random variable in the sense of Definition~\ref{p01:d20}, and $E_k$ is a function of $E_{k+1}$ (truncation). When the level is clear, the accumulated unit and its value are called briefly a unit of level $k$. The \emph{embedding multiplicity} $K_k(\tau)$ is the number of upper refinements of the unit $\tau$ that have positive mass. For several chains their labeling is preserved; if a chain is defined only on an event of positive mass, the formulas refer to the conditional language on this event.
\end{definition}
The embedding multiplicity counts distinct upper refinements of positive mass, not physical copies and not the number of occurrences in a text. Uniqueness of the parse and of the hierarchy is not required.

\begin{example}
Let $L=2$, let a word be distinguished at the first level and the phrase containing it at the second. Let exactly the units $(a,t_1)$, $(a,t_2)$, and $(b,t_3)$ have positive mass, that is, the word $a$ occurs in two different phrases $t_1$ and $t_2$, and the word $b$ occurs only in the phrase $t_3$. Then $K_1(a)=2$ and $K_1(b)=1$, however many times each phrase is repeated in the texts.
\end{example}

The mass of a lower unit is the sum of the masses of its upper refinements.

\begin{lemma}[Addition over embedding]\label{p01:ya4}
Let $k<L$, and let $\tau$ be a unit of level $k$.
\begin{enumerate}
\item $m_k(\tau)=\sum_t m_{k+1}(\tau,t)$.
\item $m_k(\tau)\ge m_{k+1}(\tau,t)$ for each $t$: a lower unit recurs at least as often as each of the upper ones.
\item If all upper refinements of positive mass have equal masses, then the mass of the lower unit is $K_k(\tau)$ times the mass of each of them.
\end{enumerate}
\end{lemma}
\begin{proof}
\textit{Item~1.} The events on the right partition the event on the left.

\textit{Item~2.} A sum of nonnegative masses is not less than each summand.

\textit{Item~3.} For equal shares, each of the $K_k(\tau)$ positive summands equals $m_k(\tau)/K_k(\tau)$.
\end{proof}

An incomplete text leaves several units of each level possible. The following definition gives their probabilities for a given prefix, and Lemma~\ref{p01:ya5} describes the refinement of these probabilities when the text is read and when passing to a higher level of the hierarchy. The conditional distribution of complete syntactic structures for a given beginning of a sentence and its update with each next word were introduced in probabilistic models of sentence comprehension. In \cite[Sect.~3 and~4]{ltint-ladder-hale2001}, all parses compatible with the beginning are preserved, and the cognitive load of a word is determined through the total probability of the parses rejected by this word. In \cite[Sect.~2.1, formulas~(3) and~(4)]{ltint-ladder-levy2008}, the conditional distribution of complete structures for a given beginning is defined, and it is proved that the relative entropy of the updated distribution with respect to the previous one equals minus the logarithm of the conditional probability of the new word. Here the general law of conditional probability and the previously introduced refinement law (Theorem~\ref{p01:t39}) are used, applied to accumulated semantic units.

\begin{definition}[Variants of a level of the hierarchy]\label{p01:ladder-variants}
For a prefix $x$ with $P(x)>0$ and a level $k$ put
\begin{align*}
 r^k_x(\tau)&=\mu(E_k=\tau\mid\Omega_x) &&\text{--- the probability of the unit $\tau$ at the prefix $x$},\\
 \Pi_k(x)&=\{\tau:\ r^k_x(\tau)>0\} &&\text{--- the support of the variants of level $k$}.
\end{align*}
The distribution $r^k_x$ on the units of level $k$ is called the \emph{variants of level} $k$ at the prefix $x$. A unit $\tau$ is \emph{exactly recognized} at the prefix $x$ if $\Pi_k(x)=\{\tau\}$, and \emph{recognized with reliability} $1-\varepsilon$ if $r^k_x(\tau)\ge1-\varepsilon$.
\end{definition}
If the accumulated unit $E_k$ is taken as the type of the distinguished occurrence, then $r^k_x$ and $\Pi_k(x)$ coincide with the posterior probability of the type $r_x$ and the set of possible types $\Pi(x)$ of Definition~\ref{p01:d26}, and both kinds of recognition coincide with the recognition of a type in the same definition.

\begin{lemma}[Narrowing of variants]\label{p01:ya5}
Let $x$ and $xy$ be prefixes of positive mass.
\begin{enumerate}
\item \emph{Narrowing by the text.} For each level $k$
\[
 \Pi_k(xy)\subseteq\Pi_k(x),\qquad
 r^k_{xy}(\tau)=
 \frac{r^k_x(\tau)\,\mu(\Omega_{xy}\mid\Omega_x,E_k=\tau)}
 {\sum_{\tau'}r^k_x(\tau')\,\mu(\Omega_{xy}\mid\Omega_x,E_k=\tau')}.
\]
Thus, when the text is lengthened, the support of the variants of each fixed level narrows or is preserved.
\item \emph{Narrowing by the hierarchy.} For each $k<L$
\[
 r^{k+1}_x(\tau,t)=r^k_x(\tau)\,\mu(T_{k+1}=t\mid\Omega_x,E_k=\tau),\qquad
 \sum_t r^{k+1}_x(\tau,t)=r^k_x(\tau).
\]
\item If a lower unit $\tau$ of level $k<L$ is exactly recognized at the prefix $x$, then there are at most $K_k(\tau)$ upper variants, and all of them refine precisely this unit:
\[
 \Pi_{k+1}(x)\subseteq\{(\tau,t):\ m_{k+1}(\tau,t)>0\},\qquad |\Pi_{k+1}(x)|\le K_k(\tau).
\]
\end{enumerate}
Summands of zero mass are omitted: for $r^k_x(\tau)=0$ the conditional probability given $E_k=\tau$ is not defined, and the corresponding summand or product is considered equal to zero.
\end{lemma}
Item~1 is Theorem~\ref{p01:t39} applied to accumulated types. The proof is given in Appendix~\ref{app:p01:ladder}.

The lemma does not assert that the number of variants decreases with the level number: without exact recognition, the cardinalities of the sets $\Pi_k(x)$ of different levels need not decrease monotonically.

The law of the next symbol is expressed through the variants of any level as their mixture.

\begin{lemma}[The next symbol as a mixture over units]\label{p01:ya6}
Let $x$ be a prefix of positive mass without $\mathrm{EOS}$, and let
\[
 p_x(a)=\frac{P(xa)}{P(x)},\qquad a\in\Sigma,
\]
be the \emph{law of the next symbol}, that is, the continuation law $P_x$ of Definition~\ref{p01:d18} on continuations of one symbol. Then for each level $k$
\[
 p_x(a)=\sum_\tau r^k_x(\tau)\,\mu(\Omega_{xa}\mid\Omega_x,E_k=\tau),\qquad a\in\Sigma,
\]
where the sum is taken over the units $\tau\in\Pi_k(x)$.
\end{lemma}
\begin{proof}
This is the formula of total probability over the partition $E_k$ (Theorem~\ref{p01:t39}); unambiguity of the hidden type is not assumed.
\end{proof}

The variants of levels were defined above for the law of language. To compare different continuation laws, for example the law of language and a law generated by a model, a common interpretation of a complete string is required. It must be defined also for strings that the language does not generate.

\begin{definition}[Interpretation of a complete string]\label{p01:ladder-interpretation}
The texts of the language are still given by Definition~\ref{p01:d17}. For comparison with an arbitrary generator, we introduce the \emph{augmented terminal set}
\[
 \mathcal T_N^\dagger=\mathcal T\cup\{y\in\Sigma^N:\ y\ \text{does not contain}\ \mathrm{EOS}\}.
\]
Its elements are called \emph{complete}, or terminal, strings: these are the texts with the first $\mathrm{EOS}$ no later than length $N$, as well as strings of length $N$ without $\mathrm{EOS}$ (a stop at the horizon, not a text of the language). The law of language has zero mass on the latter: $P(y)=0$ for them. A \emph{complete continuation} $w$ of a prefix $x$ satisfies the condition $xw\in\mathcal T_N^\dagger$. The \emph{interpretation} of a complete string $y$ at level $k$ is the probability $\kappa_k(\cdot\mid y)$ on the set of units of level $k$ augmented by the value $\bot$:
\[
 \kappa_k(\tau\mid y)=\mu(E_k=\tau\mid Y=y)\quad(P(y)>0),
 \qquad \kappa_k(\bot\mid y)=1\quad(P(y)=0).
\]
For any probability $Q$ on the complete continuations of a prefix $x$, its variants of level $k$ are given by the same interpretation:
\[
 r_x^{Q,k}(\tau)=\sum_w Q(w)\kappa_k(\tau\mid xw).
\]
Here
\begin{itemize}
\item $\bot$~--- a separate value ``outside the language'', which is not a unit of any level; it is not related to the element $\bot$ of the totalization of operations in Definition~\ref{p01:d08};
\item $\kappa_k(\tau\mid y)$~--- the probability of the unit $\tau$ for the complete string $y$; for positive mass $\kappa_k(\bot\mid y)=0$, and for zero mass $\kappa_k(\tau\mid y)=0$ for each unit $\tau$;
\item $w$~--- a complete continuation of the prefix $x$, and $Q(w)$ is its probability;
\item the argument $\tau$ of the variants $r_x^{Q,k}$ ranges over the units of level $k$ and the value $\bot$.
\end{itemize}
The kernel $\kappa_k$ admits different interpretations of one text and is consistent with the truncation of the hierarchy, including $\bot$: for $k<L$ we have $\kappa_k(\tau\mid y)=\sum_t\kappa_{k+1}((\tau,t)\mid y)$ and $\kappa_k(\bot\mid y)=\kappa_{k+1}(\bot\mid y)$.
\end{definition}
For $Q=P_x$ this is $r_x^k$ by the formula of total probability: $\sum_wP_x(w)\,\mu(E_k=\tau\mid Y=xw)=\mu(E_k=\tau\mid\Omega_x)$. The interpretation is determined from the language independently of the model; it is not an internal reader of a transformer.

\subsection{Stability of Observation Classes}
\label{p01:stability}
Classes that the laws of observations separate with a gap are recovered also from approximate laws. The subsection consists of one lemma, Lemma~\ref{p01:t43}, which gives the exact threshold.

The subsequent sections compare the laws of language with the laws of a model, which coincide with them only approximately. One needs to know at what accuracy of approximation the partition of objects into classes is recovered without errors from the approximate laws alone.

\begin{lemma}[Stability of observation classes]\label{p01:t43}
Let $\mathcal A$ and $\mathcal C$ be finite sets, and let $p(a,c)$ and $q(a,c)$ be laws on a finite set of outcomes for $a\in\mathcal A$, $c\in\mathcal C$, with $\operatorname{TV}(q(a,c),p(a,c))\le\varepsilon$ for all $a,c$. Put
\begin{align*}
 d(a,b)&=\max_c\operatorname{TV}\bigl(p(a,c),p(b,c)\bigr),\\
 d_Q(a,b)&=\max_c\operatorname{TV}\bigl(q(a,c),q(b,c)\bigr).
\end{align*}
Here $d(a,b)$ is the largest over contexts total variation distance between the laws of the objects $a$ and $b$, and $d_Q(a,b)$ is the same distance for the approximate laws $q$.
\begin{enumerate}
\item $|d_Q(a,b)-d(a,b)|\le2\varepsilon$ for all $a,b$.
\item Suppose that $d(a,b)=0$ exactly on the pairs of one equivalence class of an equivalence relation $\sim$ on $\mathcal A$, and $m=\min\{d(a,b):a\not\sim b\}>0$. If $4\varepsilon<m$, then for each threshold $t\in(2\varepsilon,m-2\varepsilon)$
\[
 a\sim b\iff d_Q(a,b)<t .
\]
\item The threshold of item~2 is exact: for $\varepsilon=m/4$ there exist two systems of laws $p$ and $p'$ with the same $m$ and different partitions, lying at a distance of at most $\varepsilon$ from the same system $q$; therefore no rule that uses only $q$ recovers the partition.
\end{enumerate}
\end{lemma}
\begin{proof}
\textit{Item~1} is the triangle inequality for each $c$:
\[
 \operatorname{TV}(q(a,c),q(b,c))\le\operatorname{TV}(p(a,c),p(b,c))+2\varepsilon,
\]
and symmetrically; the maximum over $c$ preserves the bound.

\textit{Item~2:} for $a\sim b$ we have $d_Q\le2\varepsilon<t$, and for $a\not\sim b$ we have $d_Q\ge m-2\varepsilon>t$.

\textit{Item~3:} take three objects, one context, and Bernoulli laws given by the probability of one: $q=(0.2;\ 0.4;\ 0.6)$, $p=(0.3;\ 0.3;\ 0.7)$, and $p'=(0.1;\ 0.5;\ 0.5)$. Both systems are at distance $0.1$ from $q$ for each object. For $p$ the classes are $\{1,2\}$ and $\{3\}$, for $p'$ they are $\{1\}$ and $\{2,3\}$, and in both cases $m=0.4=4\varepsilon$.
\end{proof}
The lemma recovers the partition given by the distance $d$. It coincides with the contextual congruence only if the declared contexts are sufficient (Theorem~\ref{p01:t24}) and the observations distinguish all classes; for uncovered contexts the conclusion is restricted to the covered domain. The lemma applies to any level of the hierarchy of observations (Definition~\ref{p01:d19}).

\subsection{New Content of a Composition and Conditional Relevance}
\label{p01:demand}
The composition of two groups of roles can create content that does not reduce to the sum of the contributions of the individual roles. This subsection introduces the factor of the first constructor and the space of joint contrasts (Definition~\ref{p01:d27}), proves its characterization, and shows that the order of formation and the degree of interaction of roles are different quantities (Proposition~\ref{p01:t44}). Then a correlation-immune composition is distinguished (Definition~\ref{p01:ladder-combination}). At the end, the conditional relevance of a pattern in the law of language (Definition~\ref{p01:d28} and Proposition~\ref{p01:t45}) and a functionally complete language (Definition~\ref{p01:d29} and Proposition~\ref{p01:t46}) are defined.

The simplest example of new content is the product $uv$ of two signs $u,v\in\{\pm1\}$. For equiprobable independent signs it is uncorrelated with any function of $u$ alone or of $v$ alone, although it is completely determined by the pair. To measure such content, functions of a pair of roles are decomposed into parts that depend on one group of roles and a remainder orthogonal to all such parts.

\begin{definition}[Factor of the first constructor and the space of joint contrasts]\label{p01:d27}
Let $X=U\times V$ be a finite product of sets of values of two independently varied groups of roles of the first constructor $f_1$ (each group may be a set of roles), let $\mu$ be a probability on $X$ with positive masses, and let $\mathcal C$ be a finite family of contexts of the second constructor with a probability $\nu$, $\nu(c)>0$. The \emph{factor of the first constructor} is the map
\[
 S:X\to\mathcal S,\qquad S(u,v)=[f_1(u,v)],
\]
which assigns to a pair of roles the class of the result by Theorem~\ref{p01:t06} or by the predictive factor (Definition~\ref{p01:d25}); here $\mathcal S$ is the set of these classes. The second constructor $F(S,c)$ is defined on the declared rectangle $\mathcal S\times\mathcal C$ and is well defined on classes by Theorem~\ref{p01:t06}. Denote
\begin{align*}
 L^2_0(\mu)&=\{g:X\to\mathbb R:\ \mathbb E_\mu g=0\} &&\text{--- centered functions, }\langle g,h\rangle=\mathbb E_\mu[gh],\\
 V_U&=\{g\in L^2_0(\mu):\ g(u,v)=g_1(u)\} &&\text{--- functions of the first group of roles},\\
 V_V&=\{g\in L^2_0(\mu):\ g(u,v)=g_2(v)\} &&\text{--- functions of the second group of roles},\\
 H_0&=L^2_0(\mu)\cap(V_U+V_V)^\perp &&\text{--- the space of joint contrasts}.
\end{align*}
The elements of the space $H_0$ are called \emph{joint contrasts}. An \emph{independent contrast space} is a subspace $H\subseteq L^2_0(\mu)$ declared by the law of language; its \emph{orthogonality to the functions of individual roles} means $H\subseteq H_0$.

For independent roles $x_1,\ldots,x_r$ with a product measure, each function $g$ is uniquely decomposed into the sum
\[
 g=\sum_{I\subseteq\{1,\ldots,r\}}g_I,
\]
where $g_I$ depends only on the roles with indices from $I$ and $\mathbb E[g_I\mid x_J]=0$ for each set $J$ not containing $I$ (the Hoeffding--Efron--Stein decomposition \cite{p01-hoeffding1948,p01-efron1981}). The \emph{degree of interaction} of a function $g$ is the largest $|I|$ with $g_I\ne0$.
\end{definition}

\begin{example}
Let $U=V=\{\pm1\}$, and let the measure $\mu$ be uniform. The space $L^2_0(\mu)$ is spanned by the functions $u$, $v$, and $uv$; $V_U$ is spanned by the function $u$, $V_V$ by the function $v$, and $H_0$ by the function $uv$. The degree of interaction of the function $uv$ equals $2$.
\end{example}

\begin{proposition}[Joint contrasts]\label{p01:t44}
\begin{enumerate}
\item A function $\xi\in L^2_0(\mu)$ lies in $H_0$ if and only if $\mathbb E_\mu[\xi\mid u]=0$ and $\mathbb E_\mu[\xi\mid v]=0$.
\item For each measure $\mu$ of Definition~\ref{p01:d27}, without the assumption of independence of the groups of roles, the sum $V_U+V_V+H_0$ is direct and equals $L^2_0(\mu)$, the space $H_0$ is orthogonal to $V_U+V_V$, and
\[
 \dim V_U=|U|-1,\qquad \dim V_V=|V|-1,\qquad \dim H_0=(|U|-1)(|V|-1).
\]
If, moreover, $\mu=\mu_U\otimes\mu_V$, then $V_U\perp V_V$, and all three spaces are pairwise orthogonal.
\item For $\xi\in H_0$ and any functions $g_1(u)$, $g_2(v)$
\[
 \|\xi-g_1-g_2\|^2=\|\xi\|^2+\|g_1+g_2\|^2\ge\|\xi\|^2 ,
\]
so the best additive approximation of $\xi$ by functions of individual roles is zero.
\item The order of formation (Definition~\ref{p01:d13}) and the degree of interaction of roles are independent: the function $(uv)w$ of the signs $u,v,w\in\{\pm1\}$, formed by two constructors, has order $2$ and degree of interaction $3$; the function $uvw$, formed by one ternary constructor, has order $1$ and degree $3$; the function $S(u,v)=u$ followed by $F(S,c)=S$ has order $2$ and degree $1$.
\end{enumerate}
\end{proposition}
\begin{proof}
\textit{Item~1:} $\xi\perp V_U$ is equivalent to $\mathbb E[\xi g_1(u)]=0$ for all centered $g_1$, and since $\mathbb E\xi=0$, for all $g_1$. This is equivalent to $\mathbb E\bigl[\mathbb E[\xi\mid u]\,g_1(u)\bigr]=0$ for all $g_1$, that is, $\mathbb E[\xi\mid u]=0$ for positive masses; likewise for $v$.

\textit{Item~2:} a function from $V_U$ is given by a function $g_1$ on $U$ with $\mathbb E_{\mu_U}g_1=0$, where $\mu_U$ is the marginal of the measure $\mu$ on $U$. The marginal is positive, so centering is one nontrivial linear condition, and $\dim V_U=|U|-1$; likewise $\dim V_V=|V|-1$. If $g_1(u)=g_2(v)$ for all $(u,v)\in U\times V$, then $g_1$ is constant, and a centered constant equals zero; therefore $V_U\cap V_V=0$ and $\dim(V_U+V_V)=|U|+|V|-2$. For positive masses $\langle\cdot,\cdot\rangle$ is an inner product on $L^2_0(\mu)$, and $H_0$ is the orthogonal complement of the subspace $V_U+V_V$ in $L^2_0(\mu)$. Hence $L^2_0(\mu)=(V_U\oplus V_V)\oplus H_0$ and $\dim H_0=(|U||V|-1)-(|U|+|V|-2)=(|U|-1)(|V|-1)$. For a product of measures $\mathbb E[g_1(u)g_2(v)]=\mathbb E g_1\,\mathbb E g_2=0$, so $V_U\perp V_V$.

\textit{Item~3:} by item~1, $\xi$ is orthogonal to all functions of one group of roles, including constants, so $\langle\xi,g_1+g_2\rangle=0$, and the norm of the difference decomposes by the Pythagorean theorem.

\textit{Item~4:} for uniform independent signs, the function $uvw$ is orthogonal to all functions of any two of the three signs, that is, it is a pure interaction of degree three, while the function $u$ is of degree one; the orders of formation are counted by histories.
\end{proof}
The functional decomposition by interactions is applied, in particular, in the experimental study of compositional tasks by Arora and coauthors \cite[Sect.~2.2--3.2]{c4-arora}. Here the space of contrasts is specified independently of the architecture and training of the model.

A special case arises when every centered function of the class of the result of the first constructor is a joint contrast.

\begin{definition}[Correlation immunity]\label{p01:ladder-combination}
Under the conditions of Definition~\ref{p01:d27}, denote by
\[
 L^2_0(S)=\{\phi\circ S:\ \phi:\mathcal S\to\mathbb R,\ \mathbb E_\mu[\phi(S)]=0\}\subseteq L^2_0(\mu)
\]
the space of centered functions of the class $S(u,v)$. The factor $S$ is called a \emph{correlation-immune composition} with respect to two groups of roles and the measure $\mu$ if
\[
 L^2_0(S)\subseteq H_0 .
\]
\end{definition}
By Proposition~\ref{p01:t44}, this is equivalent to $\mathbb E[\phi(S)\mid u]=\mathbb E\phi(S)=\mathbb E[\phi(S)\mid v]$ for each function $\phi$ of the class, that is, to statistical independence of $S$ from each group separately, not from their joint pair. For combining devices with independent input sequences, the vanishing of the mutual information between the output and each set of $m$ inputs is called correlation immunity of order $m$ \cite[Sect.~II]{ltint-ladder-siegenthaler1986}; our composition is correlation-immune in the indicated sense for $m=1$ for a function of two groups of roles, and independence of the groups themselves is not assumed here. This is a special linguistic contract, not a property of all patterns.

\begin{example}
For equiprobable independent signs $u,v\in\{\pm1\}$ the factor $S(u,v)=uv$ is correlation-immune: for each value of $u$ the quantity $S$ takes the values $\pm1$ with probability $1/2$, so $\mathbb E[\phi(S)\mid u]=\mathbb E\phi(S)$, and likewise for each value of $v$.
\end{example}

A joint contrast $\xi\in H_0$ is new content of the composition: it cannot be obtained by summing the contributions of individual roles, and when any one group of roles is removed, its best approximation equals zero. The dimension of the space of joint contrasts is the same for independent and for dependent groups of roles. Independence is needed only for the orthogonality of $V_U$ and $V_V$, that is, for the additive part of a function to decompose into orthogonal contributions of the individual groups.

The order of formation is determined by the history of independent constructors, not by the degree of the decomposition of the function by interactions. Not every semantic operation need have a nonzero joint contrast. The witnesses of Subsection~\ref{p01:pwitness} give the joint contrasts $\chi=uv$ and $\xi=f(u+v)$.

The extent to which a pattern is needed for predicting a continuation when other patterns are already known is measured by the conditional mutual information in the law of language.

\begin{definition}[Conditional relevance of a pattern]\label{p01:d28}
Suppose that a probability is given on pairs consisting of a prefix and a text context: the law of language on prefixes together with a declared measure of contexts. Consider the random variables:
\begin{itemize}
\item $C$~--- a text context;
\item $Y$~--- the continuation of the text after the prefix and the context, distributed by the contextual continuation law;
\item $S$~--- the pattern under study: a type, a filled structure, or a class of content;
\item $N$~--- other chosen structural observations: grammatical, semantic, logical, rhetorical.
\end{itemize}
$S$ and $N$ are functions of the prefix and the context, specified from the language. The \emph{conditional relevance} of a pattern $S$ given known $N$ is the conditional mutual information
\[
 K_S=I(S;Y\mid N,C).
\]
\end{definition}

\begin{proposition}[Properties of conditional relevance]\label{p01:t45}
\begin{enumerate}
\item $K_S\ge0$, and $K_S=0$ if and only if $S$ and $Y$ are conditionally independent given $(N,C)$; in particular, $K_S=0$ if $S$ is a function of $(N,C)$.
\item For an observation $Y'=\varphi(Y,N,C)$, where $\varphi$ is an arbitrary map, $I(S;Y'\mid N,C)\le K_S$ holds.
\item For a joint system $S_{\mathrm{all}}=(S_1,\ldots,S_m)$
\[
 K_{S_{\mathrm{all}}}=\sum_{i=1}^mI(S_i;Y\mid N,C,S_1,\ldots,S_{i-1}),
\]
and independence of the patterns is not needed for this.
\item If the continuation law depends on the prefix only through $(N,C)$, then $K_S=0$ for any $S$: the frequency of occurrence of a pattern without an influence on the continuation law does not create conditional relevance.
\end{enumerate}
\end{proposition}
\begin{proof}
\textit{Item~1} is the nonnegativity of conditional mutual information and its vanishing exactly under conditional independence. \textit{Item~2} is the data processing inequality for fixed $(N,C)$. \textit{Item~3} is the chain rule. All three facts are standard \cite[Ch.~2]{p01-cover2006}.

\textit{Item~4:} if the law of $Y$ for a given prefix and context depends only on $(N,C)$, then $Y$ is conditionally independent of the prefix, and hence of its function $S$, given $(N,C)$.
\end{proof}
Conditional relevance is a property of the law of language, not of any representation. If $S$ is determined by $N$, nested or logically connected objects add no independent functional directions.

Finally, we define a language in which all constructors of the algebra are used and their results are observable.

\begin{definition}[Functionally complete language]\label{p01:d29}
Let $A$ be a finite typed partial algebra with constructors $F$ and observations, and let a finite probabilistic language realize its objects: each object $a\in C_q$ has manifestations declared in the language, that is, texts or nonempty contiguous fragments of texts of positive mass with the content $a$; this means that the term graph of such a text contains an occurrence with the value~$a$. A \emph{use} of a constructor $f$ on a tuple $a=(a_1,\ldots,a_m)$ is a nonempty contiguous fragment of a text that is declared in the language as an application of $f$ to~$a$ and contains manifestations of the arguments $a_1,\ldots,a_m$; if the result $f(a)$ is defined, the term graph of this text contains an occurrence formed by the constructor $f$ from occurrences with the values $a_1,\ldots,a_m$. The language is \emph{functionally complete} for $A$ if for each constructor $f\in F$ and each type-admissible tuple $a$ declared in the language,
\begin{itemize}
\item there exist manifestations of the arguments and uses of $f$ of positive mass;
\item the class of the result $[f^+(a)]$, including $\bot$ if preservation of undefinedness is declared, is determined by the continuation laws of this use in text contexts of positive mass;
\item the manifestations of the result have the same semantic type as the object in independent use.
\end{itemize}
The structure is \emph{demanded} by the language if for each pair of distinct classes $[a]\ne[b]$ of one type there exist their manifestations $x_a$, $x_b$ and a text context $c$ of positive mass with $p^c_{x_a}\ne p^c_{x_b}$.
\end{definition}
Functional completeness is a property of the law of language that is verified before any model is considered; it is not an assumption of a ready internal operator. The appearance of a word does not testify to the use of all operations connected with it. If a law lacks a distinguishing functional use, the frequency of other uses does not compensate for the loss of distinguishability.

For a finite algebra, demand gives a finite system of text contexts that distinguishes all classes.

\begin{proposition}[Finite separating system of text contexts]\label{p01:t46}
Suppose that the algebra $A$ is finite and the structure is demanded by the language.
\begin{enumerate}
\item There exists a family of at most $\sum_qk_q(k_q-1)/2$ text contexts, where $k_q=|C_q/{\approx_q}|$, with chosen manifestations for each pair of distinct classes of one type. For each such pair, one of the chosen contexts has positive mass for both manifestations and distinguishes their continuation laws.
\item If, moreover, the language is functionally complete, the class of each result $f^+(a)$ of a declared tuple is determined by the continuation laws of the corresponding use of the constructor in text contexts of positive mass.
\end{enumerate}
\end{proposition}
\begin{proof}
\textit{Item~1.} For each pair of distinct classes of one type, choose manifestations and a distinguishing text context from the definition of demand. The number of pairs equals $\sum_qk_q(k_q-1)/2$, and coinciding contexts can be counted once.

\textit{Item~2} follows directly from the requirement of functional completeness for each declared use of a constructor.
\end{proof}
Contexts and observations are chosen from the language, not from any model. A pairwise system of witnesses need not distinguish arbitrary manifestations of these classes: the continuation laws of different manifestations of one class may differ. The conditions for recovering the class of an arbitrary manifestation are formulated separately in Proposition~\ref{p01:t37}. The distinction between the structural irreducibility of an operation and its distinguishability by a finite set of inputs and outputs is essential also in the experimental setting of Ma and Anand \cite[Sect.~2.1, 5]{g10-ma-anand2026}; a finite system of tests there does not establish inexpressibility in all possible contexts.

\medskip\noindent\textbf{Part III. Witnesses.} The third part shows that the notions of Parts I and II are realized together on explicitly specified languages. A \emph{witness} is an explicitly constructed example on which the conditions of the corresponding definitions hold simultaneously. Subsection~\ref{p01:witness} constructs a constructive multilevel speech class with unique canonical expressibility. Subsection~\ref{p01:pwitness} specifies on its words probabilistic laws in which the continuation law depends on the new content of the composition, as well as two general families: the cyclic one and the language of the full signature for an arbitrary finite algebra. The subsequent sections use these languages as witnesses: the constructions and laws are specified here, and the statements about the model there.

\subsection{A Constructive Multilevel Speech Class}
\label{p01:witness}
The first witness is a finite class of structured contents and a language in which each such content has a unique canonical form. The class includes nested object expressions, relations, propositions, conjunctions, and law descriptions. The boundedness of the class allows us to study architectural realizability in the subsequent sections without assuming a solution of the problem for an arbitrary natural language.

Item~\ref{p01:b01} specifies the contents (Definition~\ref{p01:witness:carriers}) and their interpretation in a world (Definition~\ref{p01:witness:world}). Item~\ref{p01:b02} specifies the grammar (Definition~\ref{p01:witness:grammar}) and proves its semantic correctness (Theorem~\ref{p01:t09}) and the finiteness of the class (Theorem~\ref{p01:t10}). In item~\ref{p01:verbal} each content receives a unique expression (Theorem~\ref{p01:t11}). Item~\ref{p01:closure} introduces operations on contents (Definition~\ref{p01:witness:operations}) and proves their correctness (Theorem~\ref{p01:t13}). In item~\ref{p01:example} all these properties are verified on a world of four objects.

\subsubsection{Carriers and Worlds}
\label{p01:b01}
The contents of the speech class are built by levels. Object descriptions are formed from the names of objects, propositions from descriptions and relations, and conjunctions from propositions. Law descriptions form a separate type. The number of levels and the lengths are bounded, so the class is finite.

\begin{definition}[Carriers of the speech class]\label{p01:witness:carriers}
Let the following be given:
\begin{itemize}
\item $U$~--- a finite set of objects, $|U|\ge4$;
\item $B$~--- a finite nonempty set of names of basic binary relations with a distinguished name $E\in B$, called immediate succession;
\item $r\notin B$~--- an additional relation name;
\item $J\ge3$~--- the largest depth of an object description;
\item $K\ge3$~--- the largest length of a composition of relations;
\item $D\ge3$~--- the largest number of distinct members of a conjunction.
\end{itemize}
The numbers $J,K,D$ are integers. We set
\begin{align*}
 B_\pm&=B\times\{+,-\},\\
 T&=U\times B_\pm^{\le J},\\
 R&=B\sqcup\{r\}\sqcup B^{2..K},\\
 P&=T\times R\times T,\\
 C&=\{A\subseteq P:1\le |A|\le D\},\\
 L&=\{r\}\times B^{2..K}.
\end{align*}
Here
\begin{itemize}
\item $T$~--- object descriptions;
\item $R$~--- names and formal composite relations;
\item $P$~--- propositions;
\item $C$~--- conjunctions;
\item $L$~--- law descriptions;
\item the superscripts $\le J$ and $2..K$ denote words of the corresponding lengths.
\end{itemize}
All unions of types are tagged. The \emph{semantic carrier} is the set $S=T\sqcup R\sqcup P\sqcup C\sqcup L$.

A named object $a$ is represented by the pair $(a,\varepsilon)$, where $\varepsilon$~--- the empty word. For a nonempty $w\in B^{1..K}$ we denote by $\operatorname{rel}(w)$ the basic name for $|w|=1$ and the tagged formal composite object for $|w|\ge2$. The name $r$ is not identified with $\operatorname{rel}(w)$.
\end{definition}

Names receive values in a world. A world specifies relations between objects, and the denotations of descriptions and the truth of propositions are computed from these relations. The composition of relations is denoted by a semicolon, as in Lemma~\ref{p01:t08}.

\begin{definition}[World, denotation, and truth]\label{p01:witness:world}
A \emph{world} $W$ of the speech class specifies relations $E_b\subseteq U\times U$ for all $b\in B$ and a relation $E_r\subseteq U\times U$. For $w=b_1\cdots b_k$ we set
\[
 E_w=E_{b_1};\cdots;E_{b_k}.
\]
The denotations of object descriptions are specified recursively:
\begin{align*}
 \operatorname{den}_W(a,\varepsilon)&=\{a\},\\
 \operatorname{den}_W(a,w(b,+))&=\{v:\exists u\in\operatorname{den}_W(a,w),\
 E_b(u,v)\},\\
 \operatorname{den}_W(a,w(b,-))&=\{v:\exists u\in\operatorname{den}_W(a,w),\
 E_b(v,u)\}.
\end{align*}
The denotations of the basic names, of the name $r$, and of the formal words from $R$ are the corresponding relations $E_b$, $E_r$, and $E_w$. Truth is specified by the formulas
\begin{align*}
 \operatorname{True}_W(t,\rho,t')&\Longleftrightarrow
 \exists u\in\operatorname{den}_W(t),\
 \exists v\in\operatorname{den}_W(t'):\
 (u,v)\in\operatorname{den}_W(\rho),\\
 \operatorname{True}_W(A)&\Longleftrightarrow
 \forall p\in A,\ \operatorname{True}_W(p),\\
 \operatorname{True}_W(r,w)&\Longleftrightarrow E_r=E_w.
\end{align*}
Here
\begin{itemize}
\item $t,t'\in T$~--- object descriptions, and $\rho\in R$~--- the relation of the proposition;
\item $A\in C$~--- a conjunction;
\item $(r,w)\in L$~--- a law description.
\end{itemize}
\end{definition}
Thus each successive description operator applies the direct or inverse image of a relation to the already formed object description. A denotation may contain several objects or be empty.

The content does not depend on truth. Distinct triples and formal words are not identified by the coincidence of denotations in one world.

\begin{example}
Let $U=\{A,B,C,D\}$, and let $E=\{(A,B),(B,C),(C,D)\}$ in the world. The description $(A,(E,+)(E,+))$ has the denotation $\{C\}$, since the direct image of $\{A\}$ is $\{B\}$, and the direct image of $\{B\}$ is $\{C\}$. The description $(D,(E,+))$ has an empty denotation. Both descriptions belong to the carrier $T$.
\end{example}

For the basic witness $B=\{E\}$ suffices. In the basic family of worlds $E_r=E_E^g$, where $g\in\{2,3\}$; the true $g$ does not enter the lexical rules. When the world is fixed, the letter $E$ below denotes also the relation that the world assigns to the distinguished name. An extended family $E_r=E_w$ for $w\in B^{2..K}$ is admissible, but it is not required for the basic witness.

In a general model other kinds of object attributes are admissible as well: for example, ``red book'' and ``book of red color'' may express one object--attribute structure. Introducing an additional grammar for this example is not required.

\subsubsection{Grammar and Semantic Correctness}
\label{p01:b02}
Contents are expressed by strings of words. The strings are generated by a grammar in which the content of each node of the tree is computed from the contents of its children. Such a computation is called synthesis of attributes (cf.~\cite{knuth1968}), and the content of a node is its \emph{attribute}.

\begin{definition}[Grammar of the speech class]\label{p01:witness:grammar}
\begin{enumerate}
\item The \emph{lexicon} consists of the following words:
\begin{itemize}
\item $n_a$~--- the canonical one-word lexeme of an object $a\in U$;
\item $n'_a$~--- a second unambiguous name of the same object, called an \emph{alias};
\item $n_*$~--- a special lexeme denoting exactly two distinct names $A,D$;
\item $l_b$~--- a one-word lexeme of the relation $b\in B$, and $l_r$~--- the lexeme of the name $r$;
\item service words of fixed phrases, each such word being a separate terminal.
\end{itemize}
The lexemes of names and relations are distinct from one another and do not coincide with the service words. The only ambiguous lexeme of names is $n_*$. The alphabet $\Sigma$ is the finite union of all these words.
\item The \emph{main nonterminals} NP, REL, PROP, CONJ, LAW correspond to the carriers $T,R,P,C,L$. The auxiliary nonterminals NAME, BASE, UNKNOWN, WORD represent names and words of relations.
\item The \emph{rules} are listed in Appendix~\ref{app:p01:grammar}. A rule determines the attribute of a parent node from the attributes of its children. There are no rules with an empty right-hand side, and the rules with a single nonterminal on the right-hand side form an acyclic graph.
\item The \emph{input} is an ordinary sequence of words without a ready-made tree and without the boundaries of internal constituents.
\end{enumerate}
\end{definition}

To parse a segment, one must know what type of content is expected in it. The expected type of a complete segment is fixed by the speech act: an observation segment has the type CONJ, an atom query the type PROP, and a law query the type LAW. This is part of the context of use from Definition~\ref{p01:d07}, and not a hint of the content. For an expected type $q$ the set of contents of a string is denoted $\operatorname{Sem}_q$. A PROP and a one-element CONJ may have one expression of different types.

The limit $D$ bounds the number of distinct members of a conjunction, but not the number of repetitions. Therefore a separate finite bound $N$ on the length of a segment is introduced. The number $N$ is chosen not smaller than the upper bound on the length of the canonical expressions from Theorem~\ref{p01:t11}. A common limit on the totality of segments and answers is not specified here.

A rule tree is called \emph{admissible} if each of its nodes is an instance of one of the rules of Appendix~\ref{app:p01:grammar} and the restrictions of this rule hold. The grammar is consistent with the contents if each admissible rule tree gives exactly one content of the required type and its denotation is computed by parts. The \emph{local semantic rule} of a constructor is the formula of Definition~\ref{p01:witness:world} that expresses the denotation of the parent attribute through the attributes of the children.

\begin{theorem}[Semantic correctness of the grammar]\label{p01:t09}
\begin{enumerate}
\item Each admissible rule tree has a unique root attribute that belongs to the corresponding carrier.
\item The denotation of this attribute satisfies the local semantic rules.
\item For each syntactic constructor the condition of compositional semantics of Definition~\ref{p01:d07} holds.
\end{enumerate}
\end{theorem}
\begin{proof}
We proceed by induction on the tree and consider the rules in turn.
\begin{itemize}
\item The rules NAME, BASE, and UNKNOWN give a declared object or a relation symbol.
\item The rule NP adds one image operator with depth at most $J$. The denotation corresponds to the definition of the direct or inverse image.
\item WORD adds a label on the left, and REL sends a word to $\operatorname{rel}(w)$ preserving the order.
\item PROP forms a triple, permuting the arguments in the inverse form. Its denotation is the required existential proposition.
\item CONJ forms a one-element set or a union. The truth of a union is equivalent to the truth of both sets of members.
\item LAW forms a pair with the interpretation of the equality of relations.
\end{itemize}
The restrictions $J,K,D$ are built into the rules, so each result lies in its carrier. To each rule a fixed function of the attributes of the children is assigned, so the attribute of a chosen tree is unique and the condition of compositionality holds.
\end{proof}
Ambiguity is possible owing to the choice of a tree or of a lexical rule, and not owing to ambiguity of the function for a fixed tree. Grammatical correctness does not mean the truth of the text.

\begin{theorem}[Finiteness of the semantic class]\label{p01:t10}
\begin{enumerate}
\item All semantic carriers are finite; their cardinalities are
\begin{align*}
 |T|&=|U|\sum_{j=0}^J(2|B|)^j,\\
 |R|&=|B|+1+\sum_{k=2}^K|B|^k,\\
 |P|&=|T|^2|R|,\\
 |C|&=\sum_{d=1}^{\min(D,|P|)}\binom{|P|}{d},\\
 |L|&=\sum_{k=2}^K|B|^k.
\end{align*}
\item The grammar is finite, and for a fixed $N$ the set of admissible strings is finite.
\item Even without the bound $N$, a particular nonempty string admits only a finite number of parse trees.
\end{enumerate}
\end{theorem}
\begin{proof}
\textit{Item~1.} Bounded words over a finite alphabet form a finite union of finite powers. The formulas follow from the cardinalities of products, tagged unions, and subsets of given sizes.

\textit{Item~2.} The auxiliary attributes are also finite, so the rule schemes unfold into a finite list. The bound $N$ gives a finite number of strings.

\textit{Item~3.} For a fixed nonempty string of length $n$ the original tree has $n$ terminal leaves, since there are no empty productions. After suppressing the chains of vertices with a single descendant, the number of branching vertices does not exceed $n-1$: the sum of the numbers of descendants minus one over the branching vertices equals $n-1$. The length of each chain of unary rules between nonterminals is bounded by the number of vertices of the finite acyclic graph of these rules (Appendix~\ref{app:p01:grammar}); a terminal rule may end the chain. Consequently, the number of vertices of the tree is bounded. The sets of labels and rules are finite, so the number of such trees is finite.
\end{proof}

\subsubsection{Unique Expressibility}
\label{p01:verbal}
One content can be expressed by many strings, whereas a string with the lexeme $n_*$ has several contents. The following theorem selects for each content one string that is understood in a unique way, and estimates its length.

\begin{theorem}[Canonical expressibility]\label{p01:t11}
\begin{enumerate}
\item For each final type
\[
 q\in\{\mathrm{NP},\mathrm{REL},\mathrm{PROP},\mathrm{CONJ},\mathrm{LAW}\}
\]
and each content $s$ of its carrier there exists a canonical string $\operatorname{verb}_q(s)$ for which
\[
 \operatorname{Sem}_q(\operatorname{verb}_q(s))=\{s\}.
\]
\item The number of words in the canonical forms is bounded, respectively, by
\begin{align*}
 M_{\mathrm{NP}}&=1+4J,\\
 M_{\mathrm{REL}}&=2K+2,\\
 M_{\mathrm{PROP}}&=11+8J+2K,\\
 M_{\mathrm{CONJ}}&=D(12+8J+2K)-1,\\
 M_{\mathrm{LAW}}&=2K+3.
\end{align*}
\item For $N\ge\max_q M_q$ all these forms belong to the bounded language.
\end{enumerate}
\end{theorem}
The proof and the explicit construction are given in Appendix~\ref{app:p01:canonical}. Uniqueness of the content does not require uniqueness of the tree.

For $J=K=D=3$ the value $N=125$ suffices. For the grammar of Definition~\ref{p01:witness:grammar} with these parameters and $B=\{E\}$ the number 125 is also the exact bound of complete coverage of the semantic class (Appendix~\ref{app:p01:canonical}). It is not a universal lower bound for other languages or for the context of a transformer. The result establishes the existence of linguistic expressions, but not the way in which a transformer computes them internally.

\subsubsection{Semantic Operations and the Use of a Law}
\label{p01:closure}
From some contents one can obtain others: extend a description, join relations, build an inference along a chain of propositions, and apply a law. The operations are not defined for all arguments, since the result must remain in the same bounded class.

\begin{definition}[Semantic operations of the speech class]\label{p01:witness:operations}
The following partial operations are defined on the carriers of Definition~\ref{p01:witness:carriers}.
\begin{enumerate}
\item \emph{Extension of a description}: $\operatorname{append}_{b,\pm}(a,w)=(a,w(b,\pm))$ for $|w|<J$.
\item \emph{Composition of relations}: $\operatorname{rel\_comp}(\operatorname{rel}(v),\operatorname{rel}(w))=\operatorname{rel}(vw)$ for nonempty words with $|v|+|w|\le K$. The name $r$ is not an operand of this operation.
\item \emph{Triple of a proposition, one-element conjunction, and union}:
\begin{align*}
 \operatorname{Prop}(t,\rho,t')&=(t,\rho,t'),\\
 \operatorname{Singleton}(p)&=\{p\},\\
 \operatorname{join}(A,A')&=A\cup A'\qquad(|A\cup A'|\le D).
\end{align*}
The inverse formulation swaps the arguments of the triple.
\item \emph{Path joining}: for named propositions with a common middle name and nonempty words of total length at most $K$
\[
 \operatorname{Path}((a,\operatorname{rel}(v),b),(b,\operatorname{rel}(w),c))
       =(a,\operatorname{rel}(vw),c).
\]
\item \emph{Use of a law}: for a presented law $\ell=(r,w)$ and a named proposition with the matching word
\[
 \operatorname{UseLaw}(\ell,(a,\operatorname{rel}(w),c))=(a,r,c),
\]
together with the inverse replacement of $r$ by $\operatorname{rel}(w)$ for a matching named proposition. The operation is defined by the form of its arguments; its use in an inference is permitted in a world in which the law and the proposition are true.
\item \emph{Law description}: for $2\le|w|\le K$ the pair $(r,w)$ is formed from a formal word.
\end{enumerate}
A proposition is called \emph{named} if both of its descriptions are names of objects.
\end{definition}

\begin{theorem}[Closure and correctness of the semantic operations]\label{p01:t13}
Let the operations be given by Definition~\ref{p01:witness:operations}.
\begin{enumerate}
\item The denotation of the result of $\operatorname{append}_{b,\pm}$ is the corresponding image of the relation $E_b$.
\item The denotation of the result of $\operatorname{rel\_comp}$ equals $E_v;E_w$.
\item The triple, the one-element conjunction, and the union have the denotational contracts (Definition~\ref{p01:d09}) declared by the truth formulas of Definition~\ref{p01:witness:world}.
\item If both premises of the operation $\operatorname{Path}$ are true, the result is true.
\item If the law and the proposition are true, the result of the operation $\operatorname{UseLaw}$ is true.
\item The denotational contract of a law description $(r,w)$ is the assertion of the equality of relations, and not the establishment of this equality.
\item Each defined result lies in the corresponding carrier and has a unique canonical expression.
\item Repeated application of $\operatorname{Path}$ to a sequence of true named edges with consistent names and total length $k\le K$ gives a true proposition with the relation $\operatorname{rel}(b_1\cdots b_k)$, where the word $b_1\cdots b_k$ is the concatenation of the relation words of these edges.
\end{enumerate}
\end{theorem}
\begin{proof}
\textit{Items~1, 3, and~6.} The denotational contracts of these operations are given directly by Definition~\ref{p01:witness:world}.

\textit{Item~2.} The equality of the denotation of a composition of relations follows from Lemma~\ref{p01:t08} by induction on the length of $w$.

\textit{Item~4.} The common name provides a single witness, so the truth of the result follows from the same lemma. If the name, the type, or the word do not match, or if the bound is exceeded, the operation is not defined even when the conclusion is true by chance.

\textit{Item~5.} A true law gives the equality $E_r=E_w$, which preserves truth under both replacements.

\textit{Item~7.} Closure follows from the domains of definition. The expressibility of all results follows from Theorem~\ref{p01:t11}.

\textit{Item~8} is proved by induction on the number of edges. The base is one true atom. At the next step a compatible $\operatorname{Path}$ with the next true edge is used.
\end{proof}
Conversely, each element of $E_w$ has a chain of witnesses of length $|w|$ by the definition of composition. This does not mean that these edges were presented in the speech.

A law is an explicit operand, and not a hidden parameter of the operation. Before the law is established, no ready-made true description is supplied. For $B=\{E\}$ and $K\ge3$ the results $E^2,E^3$ may be used further, and, for a true law, replaced by the name $r$.

\subsubsection{Joint Verification of the Properties}
\label{p01:example}
We verify the listed properties on one small world. Consider four objects with the names $A,B,C,D$. In this example the set of basic relations $B$ equals $\{E\}$; we set $J=K=D=3$. In formulas with the names, $B$ and $D$ denote objects, whereas in the formulas for the carriers and bounds they denote the set of relations and the numerical limit, respectively. The relation of immediate succession in the world equals
\[
 E=\{(A,B),(B,C),(C,D)\}.
\]
Two possible worlds have $E_r=E^2=\{(A,C),(B,D)\}$ and $E_r=E^3=\{(A,D)\}$, respectively, with one and the same grammar.

\begin{example}[Nested descriptions]
The nested description ``successors by E of successors by E of A'' has the denotation $\{C\}$. The next operator gives $\{D\}$. The inverse image after the direct one returns $\{A\}$, but is structurally different from the name $A$. Thus a composite description is indeed an operand of the next level.
\end{example}

\begin{example}[One content in two forms and an ambiguous lexeme]
The strings ``A immediately precedes B'' and ``B follows immediately after A'' have one content $(A,E,B)$. On the contrary, the two true propositions $(A,E,B)$ and $(B,E,C)$ are structurally distinct.

The lexeme $n_*$ in the first argument gives two alternatives $(A,E,B)$ and $(D,E,B)$ independently of their truth. For such a segment the asserted sets of the two parses are $\{(A,E,B)\}$ and $\{(D,E,B)\}$. By the intersection rule of Definition~\ref{p01:att} there are no unconditionally asserted propositions: the two alternatives cannot automatically be regarded as asserted facts.
\end{example}

\begin{example}[Conjunctions]
Three distinct propositions joined by the word ``and'' admit two binary bracketings with the same set of members. The differences between the trees remain. Four distinct members exceed $D$, and a repetition of one member may exceed the separate limit $N$.

For a complete CONJ segment with a unique content $A_0$ the set of asserted propositions equals $A_0$; for an explicitly permitted PROP segment it equals a one-element set. For the other types, without a speech act of assertion, it is empty. An incomplete substring is not an independent segment.
\end{example}

\begin{example}[Path joining and use of a law]
Two applications of $\operatorname{Path}$ to three edges give successively:
\begin{align*}
 &(A,\operatorname{rel}(EE),C),\\
 &(A,\operatorname{rel}(EEE),D).
\end{align*}
These results are not the original atoms. The first has, for example, the canonical form ``some of A connected by path by E then E to with some of C''. For a true two-step law we obtain $(A,r,C)$, for a true three-step law $(A,r,D)$ from the corresponding path. If the middle names do not match, $\operatorname{Path}$ is not defined. Both law descriptions are formulable independently of which law is true.
\end{example}

\begin{example}[Common role of two schemes]
The schemes $E(A,x)$ and $E(y,C)$ with $x,y\in\{B,D\}$ and the common role $x=y$ admit only two joint assignments instead of four in the independent product. This is a count of substitutions, and not of true facts in the chosen world. By Theorems~\ref{p01:t15}--\ref{p01:t16}, the projection of the joint relation of the two links onto the extreme variables gives $E^2$, which can be joined with the next link up to $E^3$.

The formal words $EE$ and $EEE$ are distinguished here even in a world with empty relations, in which both laws are true. A law template with a parameter from these words differs from the two concrete descriptions and from their truth in the world. An arbitrary such template need not have an expression in the given grammar.
\end{example}

\subsection{Probabilistic Witnesses}
\label{p01:pwitness}
This subsection specifies finite probabilistic languages (Definition~\ref{p01:d17}) on the words of the speech class of Subsection~\ref{p01:witness} and two general families. All laws are specified independently of any model.

First the world of the oriented four-cycle is constructed (Definition~\ref{p01:witness:cycle-world}). In it two constructors are applied successively, and their results are joint contrasts (Definition~\ref{p01:d27}, Proposition~\ref{p01:t47}). The two-contrast law (Definition~\ref{p01:witness:contrast-law}) makes these contrasts observable in the continuation law (Proposition~\ref{p01:t48}). The two-contrast law with an alias (Definition~\ref{p01:witness:alias-law}) separates the equality of the attribute from the equality of the continuation laws (Proposition~\ref{p01:t49}). The cyclic family (Definition~\ref{p01:witness:cyclic}, Proposition~\ref{p01:t50}) generalizes the example to $k$ classes. The language of the full signature (Definition~\ref{p01:witness:signature}, Proposition~\ref{p01:t51}) makes all constructors of an arbitrary finite algebra observable.

\subsubsection{The World of the Oriented Four-Cycle}
\label{p01:b03}
We need a simple world in which the result of a composition is determined by all its roles together and by none of them separately. Four objects are placed on an oriented cycle. A description is built from the initial name and the direction of the step, and is then compared with the final name.

\begin{definition}[Four-cycle world and two constructors]\label{p01:witness:cycle-world}
Take $U=\{0,1,2,3\}$ with canonical names $n_0,\ldots,n_3$, one basic relation $B=\{E\}$, and a world in which $E$ is an oriented cycle:
\[
 E=\{(0,1),(1,2),(2,3),(3,0)\},\qquad E_r=E^2 .
\]
The relation $E_r$ is not used in this witness. The roles $u,v,w$ take the values $\pm1$. We set
\[
 a(+1)=0,\quad a(-1)=2,\qquad a'(+1)=2,\quad a'(-1)=0 .
\]
The first constructor forms the object description
\[
 t(u,v)=\operatorname{append}_{E,v}\bigl((a(u),\varepsilon)\bigr),
\]
and the second forms the proposition
\[
 p(u,v,w)=\operatorname{Prop}\bigl(t(u,v),E,(a'(w),\varepsilon)\bigr).
\]
We denote
\begin{align*}
 \chi&=uv &&\text{--- the joint sign of the roles of the first constructor},\\
 \tau&=\chi w=uvw &&\text{--- the joint sign of the roles of the second constructor}.
\end{align*}
Here
\begin{itemize}
\item $a(u)$~--- the initial name, and $a'(w)$~--- the final one;
\item $v$~--- the direction of the step: the description $t(u,v)$ reads ``successors by $l_E$ of $n_{a(u)}$'' for $v=+1$ and ``predecessors by $l_E$ of $n_{a(u)}$'' for $v=-1$;
\item the proposition $p(u,v,w)$ has the canonical form ``some of $t(u,v)$ connected by $l_E$ with some of $n_{a'(w)}$''.
\end{itemize}
\end{definition}

\begin{proposition}[Joint contrasts in the four-cycle world]\label{p01:t47}
\begin{enumerate}
\item $\operatorname{den}(t(u,v))=\{a(u)+v\bmod4\}=\{2-\chi\}$: the description denotes the object $1$ for $\chi=+1$ and the object $3$ for $\chi=-1$.
\item The proposition $p(u,v,w)$ is true in the four-cycle world if and only if $w=\chi$. Its truth sign, equal to $+1$ for a true and $-1$ for a false proposition, equals $\tau$.
\item Let $u,v,w$ be independent and equiprobable. Then $\chi$ lies in the space of joint contrasts $H_0$ of the roles $u$ and $v$ of the first constructor, $\tau$ lies in the space of joint contrasts of the roles $\chi$ and $w$ of the second constructor, and $\tau$ is orthogonal to all functions of the pair $(u,v)$ and to all functions of $w$.
\item The description $t(u,v)$ has formation order $1$, and the proposition $p(u,v,w)$ has order $2$. The interaction degrees of $\chi$ and $\tau$ as functions of the roles $u,v,w$ equal $2$ and $3$.
\end{enumerate}
\end{proposition}
\begin{proof}
\textit{Item~1.} In the cycle the direct image of a point $a$ equals $\{a+1\}$, and the inverse image equals $\{a-1\}$ modulo $4$. Enumerating the pairs $(u,v)=(+1,+1),(+1,-1),(-1,+1),(-1,-1)$ gives the objects $1,3,3,1$ for $\chi=+1,-1,-1,+1$.

\textit{Item~2.} By the definition of truth the proposition is true if and only if $(2-\chi,a'(w))\in E$. Of the pairs in $E$ with first element $1$ or $3$ only $(1,2)$ and $(3,0)$ occur. Therefore for $\chi=+1$ we need $a'(w)=2$, that is, $w=+1$, and for $\chi=-1$ we need $a'(w)=0$, that is, $w=-1$.

\textit{Item~3.} We have $\mathbb E[\chi\mid u]=u\,\mathbb Ev=0$ and $\mathbb E[\chi\mid v]=0$, so $\chi\in H_0$ by Proposition~\ref{p01:t44}. The quantities $\chi$ and $w$ are independent and equiprobable, and the same argument gives $\tau=\chi w\in H_0$ for the roles $\chi$ and $w$. Finally, $\mathbb E[\tau\mid u,v]=uv\,\mathbb Ew=0$ and $\mathbb E[\tau\mid w]=w\,\mathbb E[uv]=0$; hence $\mathbb E[\tau\,g(u,v)]=0$ and $\mathbb E[\tau\,h(w)]=0$ for all functions $g$ and $h$.

\textit{Item~4.} Names are generators of order $0$. The description is obtained by one constructor from a name, and the proposition by one constructor from a description and a name (Definition~\ref{p01:d13}). The functions $uv$ and $uvw$ are products of independent equiprobable signs; their conditional expectations for any set of roles that does not contain all the factors are zero. Therefore the decompositions of Definition~\ref{p01:d27} consist of a single component on the sets $\{u,v\}$ and $\{u,v,w\}$.
\end{proof}
The quantity $\chi$ determines the denotation of the description, but not its whole content: the four descriptions $t(u,v)$ are distinct, whereas they have two denotations. For the observation of the denotation the factor $\chi$ suffices. It is precisely this factor that is used in the probabilistic law below.

It should not be identified with the class of contextual equivalence of the full signature (Theorem~\ref{p01:t06}). In particular, for a union of conjunctions the definedness of the operation depends on the number of distinct formal propositions, and not only on their truth. Two descriptions of one denotation may therefore be distinguished in a context in which the limiting number of members of a conjunction is reached. The general factor structure of the speech class does not change. For the contrast observed here, the example realizes item~4 of Proposition~\ref{p01:t44}: the function $(uv)w$ is formed by two constructors and has interaction degree $3$.

\subsubsection{The Two-Contrast Law}
\label{p01:b04}
We specify on the words of the speech class a finite probabilistic language in which the next symbol depends on the joint contrasts $\chi$ and $\tau$. After the first constructor the choice of the word ``by'' or ``back'' reflects the sign $\chi$, and after the second constructor the choice between the word ``and'' and the end of the text reflects the sign $\tau$.

\begin{definition}[Two-contrast law]\label{p01:witness:contrast-law}
Let the roles $u,v,w$ of Definition~\ref{p01:witness:cycle-world} be independent and equiprobable, and let
\[
 \pi(+1)=\tfrac34,\qquad \pi(-1)=\tfrac14 .
\]
The text is generated as follows.
\begin{enumerate}
\item The prefix $x_1(u,v)$ is the string ``some of'' $t(u,v)$ ``connected'', where the description $t(u,v)$ is written in canonical form.
\item The next symbol is ``by'' with probability $\pi(\chi)$ and ``back'' with probability $1-\pi(\chi)$; after ``back'' comes ``by''. These two cases are called the direct and the inverse branches.
\item In the direct branch the text continues with the words $l_E$ ``with some of'' $n_{a'(w)}$. The resulting prefix $x_2(u,v,w)$ is the complete proposition $p(u,v,w)$.
\item After $x_2(u,v,w)$ comes ``and'' with probability $\pi(\tau)$, then the fixed proposition ``$n_0$ immediately precedes $n_1$'' and the symbol $\mathrm{EOS}$; with probability $1-\pi(\tau)$ comes $\mathrm{EOS}$.
\item In the inverse branch the text ends with the words $l_E$ ``with some of'' $n_0$ and the symbol $\mathrm{EOS}$.
\end{enumerate}
Here $\pi(\sigma)$ is the probability with which the sign $\sigma$ leads to the first of the two continuations. The roles $u,v,w$ and the choice of branches belong to the labeled realization.
\end{definition}
All texts are grammatical (Appendix~\ref{app:p01:grammar}). In the inverse branch the role $w$ does not appear in the string, so different values of this role give the same manifestation $Y$. This is admissible by Definition~\ref{p01:d17}; the probabilities of strings are computed by summing the masses of their realizations.

\begin{proposition}[Properties of the two-contrast law]\label{p01:t48}
\begin{enumerate}
\item $P(x_1(u,v))=1/4$ and
\[
 \frac{1}{\ln3}\ln\frac{P_{x_1}(\text{``by''})}{P_{x_1}(\text{``back''})}=\chi(u,v).
\]
\item $P(x_2(u,v,w))=\pi(\chi)/8\ge1/32$ and
\[
 \frac{1}{\ln3}\ln\frac{P_{x_2}(\text{``and''})}{P_{x_2}(\mathrm{EOS})}=\tau(u,v,w).
\]
\item Let the prefixes $x_1(u,v)$ be equiprobable, and let $Y_1$ be the symbol following them. Then $Y_1$ does not depend on $u$ or on $v$ separately, whereas the conditional relevance of the joint contrast given one known role (Definition~\ref{p01:d28}) is positive:
\begin{align*}
 I(u;Y_1)&=I(v;Y_1)=0,\\
 I(\chi;Y_1\mid u)&=I(\chi;Y_1\mid v)=\tfrac34\ln3-\ln2>0 .
\end{align*}
\end{enumerate}
\end{proposition}
\begin{proof}
\textit{Item~1.} All texts begin with $x_1(u,v)$ for an equiprobable pair $(u,v)$, and $\ln\bigl(\pi(\chi)/(1-\pi(\chi))\bigr)=\chi\ln3$.

\textit{Item~2.} We have $P(x_2)=\frac14\cdot\pi(\chi)\cdot\frac12$, since $w$ is equiprobable and does not depend on the choice of branch. The ratio of the probabilities of ``and'' and $\mathrm{EOS}$ equals $\pi(\tau)/(1-\pi(\tau))=3^{\tau}$.

\textit{Item~3.} For a given $u$ the quantity $\chi=uv$ is equiprobable, hence
\[
 P(Y_1=\text{``by''}\mid u)=\tfrac12\bigl(\tfrac34+\tfrac14\bigr)=\tfrac12,
\]
and $Y_1$ does not depend on $u$; likewise for $v$. For given $u$ and $\chi$ the symbol $Y_1$ has a Bernoulli law with parameter $\pi(\chi)$, hence
\[
 I(\chi;Y_1\mid u)=H(Y_1\mid u)-H(Y_1\mid u,\chi)=\ln2-h(\tfrac34),
\]
where $h(\tfrac34)=-\tfrac34\ln\tfrac34-\tfrac14\ln\tfrac14=2\ln2-\tfrac34\ln3$ is the entropy of a Bernoulli law with parameter $\tfrac34$. Likewise for $v$.
\end{proof}
The law is specified without any model and without labels of internal constituents: the words ``by'' and ``back'', ``and'' and $\mathrm{EOS}$ are ordinary branchings of the grammar. The normalized logarithms of the probability ratios in items~1 and~2 equal the joint contrasts of the first and second constructors (Proposition~\ref{p01:t47}). Therefore the continuation law depends on the new content of the composition, and not on the individual roles. Item~4 of Proposition~\ref{p01:t45} is not applicable here: the individual roles have no conditional relevance, whereas their composition does.

\subsubsection{The Two-Contrast Law with an Alias}
\label{p01:b05}
One and the same content may have two forms after which the text continues differently. To obtain such an example, we modify the preceding law only in the choice of the final name of the direct branch.

\begin{definition}[Two-contrast law with an alias]\label{p01:witness:alias-law}
Let $0<\varepsilon<1$. In the law of Definition~\ref{p01:witness:contrast-law}, after the words ``with some of'' of the direct branch comes the canonical name $n_{a'(w)}$ with probability $\varepsilon$ and its unambiguous alias $n'_{a'(w)}$ with probability $1-\varepsilon$. After the canonical name the continuation is the same as in the original law, and after the alias the text ends with the symbol $\mathrm{EOS}$. The rest does not change. Here
\begin{itemize}
\item $\varepsilon$~--- the share of the canonical form of the name;
\item $x_2^{\mathrm{can}}(u,v,w)$~--- the resulting prefix with the canonical name;
\item $x_2^{\mathrm{al}}(u,v,w)$~--- the resulting prefix with the alias.
\end{itemize}
\end{definition}

\begin{proposition}[Properties of the law with an alias]\label{p01:t49}
\begin{enumerate}
\item The prefixes $x_2^{\mathrm{can}}(u,v,w)$ and $x_2^{\mathrm{al}}(u,v,w)$ have one content $p(u,v,w)$ and masses
\begin{align*}
 P\bigl(x_2^{\mathrm{can}}(u,v,w)\bigr)&=\varepsilon\,\pi(\chi)/8,\\
 P\bigl(x_2^{\mathrm{al}}(u,v,w)\bigr)&=(1-\varepsilon)\,\pi(\chi)/8 .
\end{align*}
\item $P_{x_2^{\mathrm{can}}}(\text{``and''})=\pi(\tau)>0$, whereas $P_{x_2^{\mathrm{al}}}(\text{``and''})=0$. Therefore, for a family of text contexts containing the empty context, $x_2^{\mathrm{can}}\equiv_{\mathrm{attr}}x_2^{\mathrm{al}}$, but $x_2^{\mathrm{can}}\not\equiv_{\mathrm{law}}x_2^{\mathrm{al}}$ (Proposition~\ref{p01:t37}).
\item The one-step laws after the prefixes $x_1(u,v)$ are the same as in the two-contrast law, and the equality of item~1 of Proposition~\ref{p01:t48} is preserved. For the prefixes $x_2^{\mathrm{can}}$ the equality of item~2 is preserved as well.
\item The complete continuation laws after $x_1(u,v)$ for $0<\varepsilon<1$ differ: in the new law the continuations with the alternative form of the name have positive mass.
\end{enumerate}
\end{proposition}
\begin{proof}
\textit{Item~1.} The alias is unambiguous (Definition~\ref{p01:witness:grammar}), so the rule NAME gives the same attribute $(a'(w),\varepsilon)$, and the propositions coincide; here $\varepsilon$ inside the pair denotes the empty word. The masses are obtained by multiplying the mass $P(x_1)=1/4$ by the probabilities of the branch, of the value of $w$, and of the choice of the name. \textit{Items~2--4} follow from the definition of the law.
\end{proof}
The two-contrast law with an alias is a witness for item~4 of Proposition~\ref{p01:t37}. For small $\varepsilon$ the canonical form is rare, but only it carries the regularity of item~2 of Proposition~\ref{p01:t48}. Equality of attributes does not replace equality of continuation laws, and the frequency of a form does not determine its functional role.

\subsubsection{The Cyclic Family}
\label{p01:b06}
The following family generalizes the four-cycle world to $k$ classes and does not use the grammar of the speech class. The name is shifted along the cycle twice, and after each shift the text names a name that most often coincides with the result.

\begin{definition}[Cyclic family]\label{p01:witness:cyclic}
Let $k\ge2$ and $d>0$, and let the world be the group $\mathbb Z/k\mathbb Z$ with the shift relations
\[
 R_v=\{(x,x+v):x\in\mathbb Z/k\mathbb Z\},\qquad v\in\mathbb Z/k\mathbb Z .
\]
The alphabet consists of the names $n_0,\ldots,n_{k-1}$, the shift lexemes $\rho_0,\ldots,\rho_{k-1}$, two markers $\mu_1,\mu_2$, and the symbol $\mathrm{EOS}$. The text has the form
\[
 n_u\,\rho_v\,\mu_1\,y_1\,\rho_c\,\mu_2\,y_2\,\mathrm{EOS},
\]
where $u,v,c\in\mathbb Z/k\mathbb Z$ are independent and equiprobable, and $y_1,y_2$ are names. The first constructor forms the image of the name $u$ under the relation $R_v$, the second the image of the obtained result under the relation $R_c$; their denotations equal
\begin{align*}
 S&=u+v\pmod k &&\text{--- the class of the result of the first constructor},\\
 S+c&\pmod k &&\text{--- the class of the result of the second constructor}.
\end{align*}
The answer names are chosen by a law that prefers the name of the current denotation:
\begin{align*}
 P(y_1=n_s\mid u,v,c)&=\frac{e^{d\,\mathbf 1\{s=S\}}}{e^d+k-1},\\
 P(y_2=n_s\mid u,v,c,y_1)&=\frac{e^{d\,\mathbf 1\{s=S+c\}}}{e^d+k-1}.
\end{align*}
We denote the probabilities of the preferred name and of each other name by
\[
 \alpha=\frac{e^d}{e^d+k-1},\qquad \beta=\frac{1}{e^d+k-1},\qquad \frac{\alpha}{\beta}=e^d .
\]
Here
\begin{itemize}
\item $k$~--- the number of classes;
\item $d$~--- the logarithm of the ratio of the probabilities of the preferred name and of another name;
\item $x_1(u,v)=n_u\rho_v\mu_1$~--- the prefix before the first answer;
\item $x_2=x_1\,y_1\,\rho_c\,\mu_2$~--- the prefix before the second answer.
\end{itemize}
The symbol $y_1$ does not depend on $c$, so its law is already determined by the prefix $x_1(u,v)$.
\end{definition}

\begin{proposition}[Cyclic family]\label{p01:t50}
\begin{enumerate}
\item $P(x_1(u,v))=1/k^2$, and the law of the next symbol after $x_1(u,v)$ depends on $(u,v)$ only through $S=u+v$. For $S\ne S'$ the total variation distance between these laws equals $\alpha-\beta>0$. Therefore the continuation law after $x_1$ is in one-to-one correspondence with the class $S$.
\item The law of the next symbol after $x_2$ depends only on $S+c$. For each fixed answer $y_1$ and each $c$ the text context $y_1\rho_c\mu_2$, continued after $x_1$, has positive mass for all $S$ and distinguishes the classes $S$ by the law of the next symbol.
\item For equiprobable independent $u,v$ the subspace
\[
 H_S=\Bigl\{g(u+v):\ \sum_{s\in\mathbb Z/k\mathbb Z}g(s)=0\Bigr\}
\]
lies in the space of joint contrasts $H_0$ of the roles $u$ and $v$ (Definition~\ref{p01:d27}) and has dimension $k-1$. For $k\ge3$ the function
\[
 \xi=\sqrt2\cos\frac{2\pi(u+v)}{k}
\]
lies in $H_S$ and has unit norm. For $k=2$ the space $H_S$ is generated by the function $(-1)^{u+v}=(-1)^u(-1)^v$, that is, by the joint sign $\chi$ when the roles are encoded by the signs $(-1)^u$ and $(-1)^v$.
\item The functions $g(S+c)$ with $\sum_sg(s)=0$ for equiprobable independent $S$ and $c$ likewise lie in the space of joint contrasts of the roles $S$ and $c$ of the second constructor.
\end{enumerate}
\end{proposition}
\begin{proof}
\textit{Item~1.} The pair $(u,v)$ is equiprobable, and the law of $y_1$ is specified through $S$. The laws for $S\ne S'$ differ only at the names $n_S$ and $n_{S'}$, where the differences of probabilities equal $\pm(\alpha-\beta)$, so the half-sum of the absolute values of the differences equals $\alpha-\beta$.

\textit{Item~2.} We have $S+c\ne S'+c$ for $S\ne S'$, and the argument of item~1 is repeated.

\textit{Item~3.} For a given $u$ the quantity $u+v$ is equiprobable on $\mathbb Z/k\mathbb Z$, hence $\mathbb E[g(u+v)\mid u]=k^{-1}\sum_sg(s)=0$; likewise for $v$, and by Proposition~\ref{p01:t44} $g(u+v)\in H_0$. The map $g\mapsto g(u+v)$ is injective, since $u+v$ takes all values, so $\dim H_S=k-1$. For $k\ge3$
\begin{align*}
 \sum_s\cos\frac{2\pi s}{k}&=0,\\
 \frac1k\sum_s2\cos^2\frac{2\pi s}{k}&=1+\frac1k\sum_s\cos\frac{4\pi s}{k}=1,
\end{align*}
since $e^{2\pi i/k}$ and $e^{4\pi i/k}$ are roots of unity different from $1$. For $k=2$ the space $H_S$ is one-dimensional and contains the nonzero function $(-1)^{u+v}$.

\textit{Item~4} is proved as item~3 with the pair $(u,v)$ replaced by the pair $(S,c)$: the quantity $S$ is equiprobable and does not depend on $c$.
\end{proof}
For $k\ge3$ the subspace $H_S$ makes up only a part of the space $H_0$, whose dimension is $(k-1)^2$ (Proposition~\ref{p01:t44}): the continuation law depends not on an arbitrary joint contrast, but on the class of the result of the first constructor. Every centered function of this class is orthogonal to the functions of the individual roles, and its best additive approximation by such functions is zero. In this sense the class $S$ is the new content of the composition.

\subsubsection{The Language of the Full Signature}
\label{p01:b07}
The last witness shows that every finite algebra admits a functionally complete language that demands its structure. A text of this language names a term of the algebra and asks whether its value equals a given element. A correct answer occurs more often than an incorrect one, so the value of the term is visible in the continuation law.

\begin{definition}[Language of the full signature]\label{p01:witness:signature}
Let $A=\bigl((C_q)_{q\in Q},F\bigr)$ be a typed partial algebra with a finite set of types $Q$, finite carriers $C_q$, and a finite set of constructors $F$, in which some carrier is nonempty or some constructor has arity~$0$.
\begin{enumerate}
\item The \emph{alphabet} of the language consists of
\begin{itemize}
\item the names $n_a$ for all $a\in C_q$ and all $q$~--- symbols of arity $0$ and type $q$;
\item the symbols $\sigma_f$ for the constructors $f:C_{q_1}\times\cdots\times C_{q_m}\rightharpoonup C_q$~--- symbols of arity $m$ with input types $q_1,\ldots,q_m$ and output type $q$;
\item the question symbols $?_s$ for all $s\in C_q\cup\{\bot_q\}$ and all $q$;
\item the answers ``yes'' and ``no'' and the symbol $\mathrm{EOS}$.
\end{itemize}
\item A \emph{term} of type $q$ is a postfix notation. A name $n_a$ with $a\in C_q$ is a term of type $q$. If $t_1,\ldots,t_m$ are terms of types $q_1,\ldots,q_m$, and the symbol $\sigma_f$ has these input types and the output type $q$, then $t_1\cdots t_m\sigma_f$ is a term of type $q$.
\item The \emph{value of a term} is given by the strict totalization $f^+$ of Definition~\ref{p01:d08}, under which an undefined result of type $q$ equals $\bot_q$:
\begin{align*}
 \operatorname{val}(n_a)&=a,\\
 \operatorname{val}(t_1\cdots t_m\sigma_f)&=f^+\bigl(\operatorname{val}(t_1),\ldots,\operatorname{val}(t_m)\bigr).
\end{align*}
\item \emph{Texts.} Let $M\ge1+\max_{f\in F}\operatorname{ar}(f)$, and let $\mathcal T_M$ be the finite set of terms of length at most $M$. Here $\operatorname{ar}(f)$ is the arity of the constructor $f$; for empty $F$ the maximum is taken to be zero. A text of the language has the form
\[
 t\ ?_s\ y\ \mathrm{EOS},
\]
where the term $t\in\mathcal T_M$ is chosen equiprobably, and $s$ is chosen equiprobably in $C_q\cup\{\bot_q\}$ for the type $q$ of the term $t$. The answer $y$ equals ``yes'' with probability $3/4$ if $\operatorname{val}(t)=s$ and with probability $1/4$ if $\operatorname{val}(t)\ne s$. The term graph of a text is the parse tree of its term~$t$ restricted to the subterms with a defined value.
\end{enumerate}
\end{definition}
The ratio of the probabilities of the answers ``yes'' and ``no'' equals $3$ in the first case and $1/3$ in the second.

\begin{proposition}[Language of the full signature]\label{p01:t51}
\leavevmode
\begin{enumerate}
\item Each text of the language decomposes uniquely into a term, a question, an answer, and the symbol $\mathrm{EOS}$, and the term has a unique parse tree. Therefore the content of a text is determined by the text itself.
\item For each term $t\in\mathcal T_M$ of type $q$ and each $s\in C_q\cup\{\bot_q\}$
\[
 P\bigl(\text{``yes''}\bigm|t\,?_s\bigr)=\begin{cases}3/4,&\operatorname{val}(t)=s,\\ 1/4,&\operatorname{val}(t)\ne s,\end{cases}
\]
and the value $\operatorname{val}(t)$, including undefinedness, is uniquely determined by the continuation laws in the text contexts $?_s$.
\item The language is functionally complete for $A$ (Definition~\ref{p01:d29}) for any observations, with all tuples and the preservation of undefinedness declared; the manifestations of an element $b$ are the terms of $\mathcal T_M$ with the value~$b$, and the declared use of $f$ on a tuple $a$ is the prefix $n_{a_1}\cdots n_{a_m}\sigma_f$. For each constructor $f$ and each tuple $a$ of its input types this prefix has positive mass, the class of the result $f^+(a)$ is determined by the continuation laws by item~2, and the term of the result has the same type and the same uses within terms as the names of the elements of this type.
\item The structure is demanded by the language (Definition~\ref{p01:d29}): for distinct $a,b\in C_q$ the context $?_a$ distinguishes the manifestations $n_a$ and $n_b$, since
\[
 P\bigl(\text{``yes''}\bigm|n_a\,?_a\bigr)=\tfrac34\ne\tfrac14=P\bigl(\text{``yes''}\bigm|n_b\,?_a\bigr).
\]
\end{enumerate}
\end{proposition}
\begin{proof}
\textit{Item~1.} The question symbols, the answers, and $\mathrm{EOS}$ do not enter terms, so a term ends before the first question symbol. The uniqueness of the parse tree of a term is Lemma~\ref{p01:t52} of Appendix~\ref{app:p01:postfix}.

\textit{Item~2.} We have $P(t\,?_s)>0$ for all such pairs, and the equality follows from the definition of the law. The value $\operatorname{val}(t)$ is the unique $s$ for which $P(\text{``yes''}\mid t\,?_s)=3/4$.

\textit{Item~3.} The term $n_{a_1}\cdots n_{a_m}\sigma_f$ has length $m+1\le M$ and therefore positive mass. Its value equals $f^+(a)$ and is determined by item~2. A term of type $q$ may take the place of a name of this type if, after the substitution, the length of the enclosing term does not exceed $M$. Here $M$ bounds only the length of the term, and not the length of the complete string with the question, the answer, and the symbol $\mathrm{EOS}$.

\textit{Item~4} is a particular case of item~2.
\end{proof}

\begin{example}
Let the algebra have one type with the carrier $\{0,1\}$ and one binary constructor $f$ defined only on the pair $(0,1)$, where $f(0,1)=1$. The term $n_0n_1\sigma_f$ has the value $1$, so after $n_0n_1\sigma_f\,?_1$ the answer ``yes'' has probability $3/4$. The term $n_1n_1\sigma_f$ has the value $\bot$, so the answer ``yes'' has probability $3/4$ only after the question $?_\bot$.
\end{example}

The language of the full signature is a general witness for Definition~\ref{p01:d29}: for any finite algebra all constructors and their definedness are observable simultaneously, and the system of text contexts $\{?_s\}$ contains $\sum_q(|C_q|+1)$ contexts. The continuation laws after names distinguish all elements, and not only the classes. Therefore the language demands the quotient structure of the algebra for any declared observations.

\paragraph{Limits of the result.}
The constructed languages define multilevel semantic objects, conditions for the preservation of roles, criteria of sufficient abstraction, the expressibility of a closed bounded class, and probabilistic laws in which the continuation law depends on the new content of the composition. The hierarchy of history, the inclusion of sets of manifestations, and the order of observational factors are not identified.

For the subsequent sections these languages provide input and output objects and continuation laws. The internal recognition of patterns and the construction of representations by a transformer, the causal use, the choice of an unknown law, and the existence of a single fixed set of weights remain tasks of the subsequent sections. Neither a universal model of natural language nor the strict fractality of language is asserted here.

\paragraph{Boundary of formal verification.} The results of the chapter and of its appendix are formalized in Lean~4 with the library Mathlib. The Lean line at the end of a statement leads to its formal version. All formal proofs rely only on the standard axioms \texttt{propext}, \texttt{Classical.choice}, and \texttt{Quot.sound}. Results of two kinds are not formalized.
\begin{itemize}
\item Proposition~\ref{p01:t45} and Lemma~\ref{p01:t52} belong to known mathematics. They are proved in the paper.
\item Propositions~\ref{p01:t47}--\ref{p01:t50} refer to concrete numerical witnesses. They are verified by direct computation in the proofs.
\end{itemize}

\section[Invariant Structure of Intermediate Representations of a Causal Transformer]{Invariant Structure of Intermediate\\ Representations of a Causal Transformer}\label{p03a:chapter}
Consider two consecutive layers of a transformer. The result
of the computation of the first layer serves as the input of the second. Suppose that these layers
admit one of the symmetries described in Chapter~\ref{ltint:p00:section}.
Then we can transform both layers consistently so that the first
writes its result in new coordinates and the second~---
reads it in the same coordinates. The numerical record of the intermediate
result may then change substantially, while the result of the
joint action of the two layers remains the same on all admissible
inputs.

What, then, is the mathematical content of the intermediate
representation? It is natural to look for it in those properties of the representation
that are preserved under all admissible transformations of this kind.

The class of admissible transformations is largely determined by the architecture
of the transformer. Thus, residual connections require a consistent choice of
coordinates in those branches of the computation whose results are added.
Normalization further restricts this choice.

In this chapter we consider twelve families of invariant structures.
A natural question arises about the completeness of the classification. Can one
determine, up to admissible transformations, uniquely from
the values of the invariants the whole system of intermediate representations
together with the operators that form and read them? The central
Theorem~\ref{p03a:t14} establishes how the possibility of such a
classification depends on the symmetry group of the computation.

Among these invariant structures we shall subsequently look for
carriers of semantic units. However, not every difference that
we can detect in the intermediate representations is accessible to the transformer
itself. In the next chapter we determine what information
the computational operators of the transformer are able to extract from these
representations and how they transform it.

This chapter studies an intermediate state of the computation whose coordinates can be changed without changing the result. The aim of the chapter~--- to separate the properties of such a state from the choice of coordinates: to find the quantities that do not change under admissible transformations, and to determine when their values determine the state up to such transformations. Section~\ref{p03a:a1} specifies the object: the complete boundary of the computation, the diagram of the computation, the representation of texts on the boundary, and the notion of a complete invariant. Section~\ref{p03a:a2} introduces the spaces of functions on texts that are accessible to linear and affine reading or are determined by the state, and proves their completeness for causal linear, affine, and bijective recodings. Section~\ref{p03a:a3} adds the actual reading operators to the state and constructs a complete invariant of the state together with the reader. Section~\ref{p03a:a4} analyzes separate families of admissible transformations: changes of channels, mixing of positions, their joint action, causal shifts, and the saturation of the group of shifts. Section~\ref{p03a:a5} separates algebraic classification from continuous and smooth classification and considers the full domain of states. Section~\ref{p03a:a6} introduces the quotient spaces of distinctions that the computation preserves beyond the external observation, and shows that they can be nonzero. Section~\ref{p03a:a7} proves the central theorem of the chapter on the classifiability of the entire intermediate structure of an instance, and Section~\ref{p03a:catalog} collects the results in a table.

In this chapter, the completeness of an invariant is understood relative to the declared class of recodings (Definition~\ref{p03a:invariant}). It does not require that for one computational role there exist a unique orbit of states or a unique set of physical elements. Different states that are not related by such a recoding may have identical responses under all admissible further uses. Conversely, comparing responses requires marking the actual reader (Definition~\ref{p03a:d4}). Therefore the classification of the intermediate structure below should be distinguished from the factorization by joint functional responses, to which the next chapter is devoted. The computation graph (Definition~\ref{ltint:p00:f01}) remains the carrier of the actual operations and not a partition of the model into disjoint functions.

\subsection{The object and admissible transformations}\label{p03a:a1}
In Chapter~\ref{sec:p01}, semantic structures were considered independently of the design of the computational model. Now the object of study becomes the computation itself: we must separate the properties of an intermediate state from the choice of its coordinates. In this section we introduce, in order, the complete boundary of the computation (Definition~\ref{p03a:d1}), the diagram of the computation and its alignment (Definition~\ref{p03a:dgr}), the representation of labeled texts (Definition~\ref{p03a:d2}), and the complete invariant (Definition~\ref{p03a:invariant}). At the end of the section we list the data that are fixed throughout the chapter.

The alignment of typed graphs and commuting maps is a known approach \cite{p03-armenta2020,p03-geiger2023}. Here the boundary is chosen relative to the complete subsequent computation.

An intermediate state is taken on a boundary between steps of the computation. For its properties not to depend on what is discarded when it is recorded, the boundary must be complete: the state on it contains everything that the subsequent computation will need.

\begin{definition}[Complete boundary of the computation]\label{p03a:d1}
Let an instance with parameters~$\theta$ (Definition~\ref{ltint:p00:f01}) process an input of length~$n$, and let $\ell$ be a boundary between steps of its computation (Definition~\ref{ltint:p00:boundary}). At the boundary of the computational step $\ell$ for length $n$ we use the notation
\[
X_{\ell,n}=\prod_{j=1}^n E_{\ell,j},
\]
where
\begin{itemize}
\item $E_{\ell,j}$~--- a finite-dimensional real space of the state of position~$j$, including several components if necessary; this is the space $E_{\ell,j,n}$ of Definition~\ref{ltint:p00:boundary} with the length index omitted for a fixed length~$n$;
\item $\theta$~--- the parameters of one fixed instance of the model.
\end{itemize}
The boundary~$\ell$ is called \emph{complete} if it is a complete live boundary in the sense of Definition~\ref{ltint:p00:boundary}, that is, if it is complete relative to the entire subsequent computation. In particular, the stored components and bypass branches may not be discarded if they are used later.

The map that sends the input of the computation to the state on the boundary~$\ell$, that is, the composition of the steps preceding this boundary, is called the \emph{prefix computation} up to the boundary~$\ell$. The input of the computation is a text. When the computation is considered on the full real space of states (Section~\ref{p03a:a5}), the input is the state at the boundary~$0$, and the prefix computation is the composition of the steps alone, without the input map.
\end{definition}

For fixed~$\theta$, each next step is determined by a typed causal operator: the type of the operator is given by the profile (Definition~\ref{ltint:p00:f01}), and causality is understood in the sense of Definition~\ref{ltint:p00:causality}. When differential calculus is used, $C^1$ regularity of these operators on the corresponding domains is assumed. The statements of this section that do not use derivatives do not require this additional assumption.

Causality within one length (Definition~\ref{ltint:p00:causality}) and prefix consistency between lengths (Definition~\ref{ltint:p00:prefix}) are different properties: a prefix consistent family of steps is causal, and the converse is false (Proposition~\ref{ltint:p00:f02}, item~2). Prefix consistency is assumed only where it is explicitly provided.

One must compare not only states but also the operators that connect them. For this purpose the computation is written as a graph of spaces and maps between them; the level of detail of such a record is chosen, and what exactly must be aligned depends on it.

\begin{definition}[Diagram of the computation and its alignment]\label{p03a:dgr}
The \emph{diagram of the computation} is a graph whose vertices are the typed spaces of values of the computation and whose arrows are the operators between them; this is the computation graph of Definition~\ref{ltint:p00:f01} in which the values serve as vertices and the operators as arrows. The \emph{granularity} of a diagram is the level of detail of the partition of the computation into arrows. A diagram is called \emph{elementary} if its arrows are elementary operators of the profile, for example addition in a residual connection, a linear map, or a normalization, and \emph{coarse} if its arrows are whole steps or blocks.

An \emph{alignment} of two diagrams of one scheme is a family of invertible maps~$C_v$ on the spaces of the vertices such that every arrow~$e$ satisfies the equality
\[
C_{\mathrm{out}(e)}\circ A_e=A'_e\circ C_{\mathrm{in}(e)},
\]
where
\begin{itemize}
\item $A_e$ and $A'_e$~--- the operators of the arrow~$e$ in the first and in the second diagram;
\item $\mathrm{in}(e)$ and $\mathrm{out}(e)$~--- the beginning and the end of the arrow~$e$; if the arrow has several arguments, $C_{\mathrm{in}(e)}$~--- the product of the maps of its arguments.
\end{itemize}
The equality is understood on the domain of the arrow: the map $C_{\mathrm{in}(e)}$ carries the domain of $A_e$ onto the domain of $A'_e$, and the equality holds at every point of this domain. The definition does not fix the external boundaries; when the labels of the texts and the coordinates of the output are fixed, the maps on the texts and on the output are required to be the identity.
\end{definition}

For a coarse diagram whose arrows are steps, alignment by linear maps coincides with the consistent change of coordinates of Definition~\ref{ltint:p00:f06}; the compatibility of alignment with the computation at the level of nodes is established by Theorem~\ref{ltint:p00:src:a08:thm:compatibility}. The alignment of diagrams requires compatibility of types, domains, shared parameters, and actual arrows; joint marked diagrams are described in Appendix~\ref{p03a:diagram}. Equality of the external functions does not by itself imply the existence of such an alignment. When aligning an elementary diagram, every typed arrow must be preserved; the alignment of the composition of a whole block is a different problem.

\begin{example}
A block with a residual connection $x\mapsto x+f(\nu(x))$ is written in an elementary diagram by three arrows: the normalization~$\nu$, the operator~$f$, and the addition $(x,u)\mapsto x+u$. In a coarse diagram the same block is one arrow. The alignment of the elementary diagram must align each of the three arrows, including the addition, whereas the alignment of the coarse diagram aligns only the whole block.
\end{example}

The state on the boundary is studied not on a single input but on a finite family of texts at once. The properties of the representation are expressed through which texts it distinguishes and which functions on texts can be read from it. It is convenient to think of a representation as a table in which every text and every position is assigned a state.

\begin{definition}[Representation of labeled texts]\label{p03a:d2}
Let $\Omega$ be a finite nonempty set of texts of length~$n$ that are admissible for all compared instances, and let $\ell$ be a fixed boundary. Here a text is a string of $n$ symbols; the end symbol required in Definition~\ref{p01:d17} is not assumed. A text is \emph{admissible} for an instance if the computation of the instance is defined on it. The \emph{representation of the first $i$ positions}, or the \emph{prefix of length}~$i$, is the map
\[
X_i(\omega)=(x_1(\omega),\ldots,x_i(\omega)),
\]
and the \emph{set of reached states} of the prefix is its image
\[
S_i=X_i(\Omega).
\]
Here
\begin{itemize}
\item $\omega\in\Omega$~--- a text;
\item $x_j(\omega)\in E_{\ell,j}$~--- the state of position~$j$ on the boundary~$\ell$ on the text~$\omega$;
\item $X_i(\omega)$~--- the state of the first $i$ positions on the text~$\omega$.
\end{itemize}
The collection of states $x_j(\omega)$ over all texts $\omega\in\Omega$ and all positions~$j$ is called the \emph{table of states}.

The texts are \emph{labeled}: each element of~$\Omega$ keeps its name, or label, and two representations are compared on texts with equal labels. Maps $C_i:S_i\to S'_i$ \emph{align} the representations $X_i$ and~$X'_i$ of one set of texts if
\[
C_i(X_i(\omega))=X'_i(\omega)\quad\text{for all }\omega\in\Omega.
\]
\end{definition}

The boundary index $\ell$ is omitted as long as one boundary is considered. The labels of the texts are fixed: a change of coordinates of the internal representation is not a permutation of the texts themselves. The compared representations have consistent sizes and types of positional blocks.

The same intermediate representation can be written in different coordinates. We need quantities that do not depend on this choice, and a criterion by which two records can be transformed into each other.

\begin{definition}[Invariant and complete invariant]\label{p03a:invariant}
Let a class of \emph{admissible transformations} of representations be given, and call two representations \emph{equivalent} if there exists an admissible transformation that aligns them. Admissible transformations of intermediate states are also called \emph{recodings}. An \emph{invariant} is a map that assigns a value to each representation so that equivalent representations receive equal values. An invariant is called \emph{complete} if, conversely, equality of its values on two representations implies their equivalence. The same terms are used for other objects on which admissible transformations act, for example for the pairs of a table of states and a reader in Theorem~\ref{p03a:t8}; there a transformation aligns two objects if it carries the first one to the second.
\end{definition}

If the admissible transformations form a group acting on representations, the equivalence classes are the orbits of this action; for an action on parameters the orbit is defined in Definition~\ref{ltint:p00:src:a08:def:orbit}. The value of an invariant may be a number, a subspace, a relation, or a set of such objects. In proofs of completeness, \emph{necessity} means that the value is an invariant, and \emph{sufficiency}~--- the construction of an aligning admissible transformation from the equality of values.

\begin{example}
Let the group of permutations of coordinates act on~$\mathbb R^d$. The multiset of coordinates of a vector is a complete invariant: two vectors with the same multiset of coordinates are carried into each other by a permutation. The sum of coordinates is an invariant but not a complete one: the vectors $(1,1)$ and $(2,0)$ have the same sum but are not carried into each other by a permutation.
\end{example}

Throughout what follows, the profile, the alphabet, the context limit, the depth, the types, the masks, and the connection scheme are fixed. The parameters of each instance are constant on its domain of definition. Invertibility of an abstract change of coordinates does not by itself guarantee that it is realized by a change of admissible parameters. In standard multi-head attention, compensating transformations of queries and keys, of values and the output matrix, and permutations of heads are known; see \cite[Definition~1, Appendix~B.1]{p03-wang2026gauge}. The authors also study the maximality of this group under special architectural and rank conditions. Here a different question is considered: complete invariants of the given actions on intermediate states, including degenerate tables and marked readers (Definition~\ref{p03a:d4}).

\subsection{Functional invariants}\label{p03a:a2}
For fixed input labels, it is convenient to describe the properties of a representation not in the space of its coordinates but in the common space of functions on texts. This makes it possible to compare spaces of functions directly and not only by their dimensions. In this section we introduce the spaces of linear and affine readings, the distinguishability relation, and the algebra of distinctions (Definition~\ref{p03a:d3}). Then we prove the completeness of the flags of these spaces for causal linear and affine recodings (Theorem~\ref{p03a:t1}), describe the algebra of distinctions (Lemma~\ref{p03a:l1}), and prove the completeness of the distinguishability relations for bijective recodings (Lemma~\ref{p03a:t2}).

Every linear functional on the state space of a prefix defines a function on texts: the text~$\omega$ goes to the value of the functional on the state $X_i(\omega)$. All such functions of all representations lie in one space of functions on texts, and therefore the readings of different representations can be compared directly, without choosing coordinates.

\begin{definition}[Function spaces and the distinguishability relation]\label{p03a:d3}
Set $H=\mathbb R^\Omega$~--- the space of real functions on labeled texts with pointwise operations. For each prefix define
\begin{align*}
L_i&=\operatorname{span}\{\text{coordinate functions }X_i\} &&\text{--- linear readings},\\
M_i&=\operatorname{span}(\{1\}\cup L_i) &&\text{--- affine readings},\\
K_i&=\{(\omega,\omega')\in\Omega^2:X_i(\omega)=X_i(\omega')\} &&\text{--- distinguishability relation},\\
A_i&=\{f\in H:f(\omega)=f(\omega')\text{ for all }(\omega,\omega')\in K_i\} &&\text{--- algebra of distinctions}.
\end{align*}
Here:
\begin{itemize}
\item the coordinate functions of $X_i$ are the functions $\omega\mapsto\lambda(X_i(\omega))$, where $\lambda$ runs over the coordinate functionals of the state space of the prefix;
\item $L_i$~--- the space of functions accessible to linear reading; its elements are called the \emph{linear readings} of the prefix;
\item $M_i$~--- the space of functions accessible to affine reading; its elements are called the \emph{affine readings};
\item $K_i$~--- the relation of equality of the reached states on labeled texts;
\item $A_i$~--- the space of all scalar functions determined by the reached state;
\item $1$~--- the constant unit function.
\end{itemize}
The spaces themselves are defined inside one and the same $H$, and not only up to an abstract isomorphism.
\end{definition}

On the empty prefix, $L_0=0$, $M_0=A_0=\mathbb R1$. For fixed $\Omega$, the spaces $L_i,M_i,A_i$ form increasing flags, that is, chains of subspaces increasing in~$i$, and the relations $K_i$ are successively refined. The definitions do not assume that all mathematically accessible reading is already realized by some operator of the transformer.

\begin{example}
Let $\Omega=\{\omega_1,\omega_2,\omega_3\}$, let the prefix consist of one position with the state space~$\mathbb R$, and let $x_1(\omega_1)=0$, $x_1(\omega_2)=1$, $x_1(\omega_3)=2$. We identify a function on~$\Omega$ with the tuple of its values $(f(\omega_1),f(\omega_2),f(\omega_3))$. Then $L_1$ is generated by the function $(0,1,2)$, and $M_1$ is generated by the functions $(1,1,1)$ and $(0,1,2)$ and is two-dimensional. All three states are distinct, so $K_1$ consists of the pairs $(\omega,\omega)$, and $A_1=H$ is three-dimensional. The function $(1,0,0)$ is determined by the reached state but is not an affine reading: an affine reading $a+bx_1$ takes the values $(a,a+b,a+2b)$, and the equalities $a=1$ and $a+b=0$ imply $a+2b=-1\ne0$.
\end{example}

Let us specify under which action these spaces form a complete invariant. A causal recoding of a sequence recomputes the state of position~$i$ through the states of positions $j\le i$. In coordinates this is a transformation with a block lower-triangular matrix, and together with its inverse it is causal relative to the full prefix dependence (Definition~\ref{ltint:p00:causality}).

\begin{theorem}[Completeness of the linear and affine flags]\label{p03a:t1}
Let the types of positions and the labels of the texts be fixed.
\begin{enumerate}
\item For a general invertible linear transformation of the sequence with a block lower-triangular matrix, the flag $(L_i)_{i=1}^n$ is a complete invariant of the representation.
\item For an invertible affine transformation of the same type, the flag $(M_i)_{i=1}^n$ is a complete invariant.
\end{enumerate}
\end{theorem}

By Definition~\ref{p03a:invariant}, the theorem means that equality of the corresponding flags of two representations is necessary and sufficient for the existence of a single invertible causal linear or affine map aligning all their reached states. The map is not chosen separately for each text.

\begin{proof}
\textit{Necessity in both items} follows from the fact that the restriction of an invertible block lower-triangular map to each prefix is invertible.

\textit{Sufficiency, item~2.} Suppose that the first $i-1$ blocks are already aligned and that their common affine hull in $H$ equals $D=M_{i-1}$. The coordinates of the $i$-th block of both representations define linear maps from the coefficient space $E_{\ell,i}^*$ to the quotient $H/D$. The equality $M_i=M'_i$ means that the images of these maps coincide. Their kernels have the same dimension. Choosing an isomorphism of the kernels and consistent complements, we obtain an invertible linear transformation of the coefficients that aligns the images in $H/D$. Therefore the difference between the target coordinates of the new block and the transformed original coordinates belongs to $D$.

This difference is expressed through the coordinates of the preceding blocks and the constant function. Consequently, there exist linear maps $C_{ij}$ and a vector $b_i$ such that
\[
x'_i(\omega)=\sum_{j\leq i}C_{ij}x_j(\omega)+b_i,
\]
and $C_{ii}$ is invertible. Induction yields one block lower-triangular map with invertible diagonal blocks; its inverse is also causal. Zero rank increments create no obstruction.

\textit{Sufficiency, item~1.} In the linear branch, $D=L_{i-1}$ is taken instead of $D=M_{i-1}$, and the constant terms are absent; the rest of the argument is the same.
\end{proof}

A recoding can also be considered without the requirement to preserve the partition of the sequence into positions. To speak about preserving this partition, we need a flag that specifies it.

\begin{definition}[Suffix kernels and the causal flag]\label{p03a:causalflag}
Let $X_{\ell,n}=\prod_{j=1}^n E_{\ell,j}$ be the state space of the sequence. The \emph{suffix kernel} of order~$i$ is the kernel of the map that keeps the first $i$ positions (the restriction of Definition~\ref{ltint:p00:prefix}), that is, the subspace of sequences whose first $i$ blocks are equal to zero. The suffix kernels, taken in decreasing order of~$i$, form an increasing flag from the zero subspace at $i=n$ to the whole of $X_{\ell,n}$ at $i=0$; it is called the \emph{causal flag}.
\end{definition}

\begin{remark}[Transfer of the positional partition]\label{p03a:rpartition}
Without the requirement to preserve the original positional partition, $L_n$ or $M_n$, respectively, suffices for the full linear or affine group. When the partition itself is transferred, the prefix restriction maps must be transferred together with it. An orthogonal map that preserves a fixed causal flag does not mix different positional blocks: it preserves each suffix kernel and its orthogonal complement, and hence the individual blocks.
\end{remark}

\begin{remark}[Variable length]
For variable lengths, common tables are constructed on the sets $\Omega_{\geq i}$, where $\Omega_{\geq i}$ is the set of all labeled texts of length at least~$i$. At each step, the functions obtained earlier are restricted to this set, and the proof of Theorem~\ref{p03a:t1} chooses one set of coefficients for all corresponding lengths. If the family is prefix consistent (Definition~\ref{ltint:p00:prefix}) and every prefix extends to the maximal length, the table of maximal length suffices. Otherwise the length labels are retained. Equality of hulls over the lengths, established independently with different coefficients, is not sufficient.
\end{remark}

The algebra of all functions determined by the finite state has a richer structure than its affine hull: it is closed under pointwise multiplication. The following lemma describes this algebra and compares its dimension with the dimension of~$M_i$.

\begin{lemma}[Algebra of distinctions]\label{p03a:l1}
Let $\Omega$ be finite. Items~1--4 hold for $i=0,\ldots,n$, and Item~5 holds for $i=1,\ldots,n$.
\begin{enumerate}
\item The space $A_i$ is a unital algebra generated by $M_i$ with respect to pointwise multiplication:
\[
A_i=\mathbb R[M_i],
\]
where $\mathbb R[M_i]$ is the smallest subalgebra of~$H$ with unit that contains~$M_i$.
\item The primitive idempotents of the algebra $A_i$ are the indicators of the classes of~$K_i$.
\item The dimension of the algebra equals the number of reached states:
\[
\dim A_i=|X_i(\Omega)|.
\]
\item The dimension of the space of affine readings is estimated as follows:
\[
\dim M_i\leq\min\left(1+\sum_{j\leq i}\dim E_{\ell,j},\,|X_i(\Omega)|\right).
\]
\item The increment of the dimension upon adding one position is bounded by the dimension of its space:
\[
0\leq\dim M_i-\dim M_{i-1}\leq\dim E_{\ell,i}.
\]
\end{enumerate}
\end{lemma}
\begin{proof}
\textit{Items~1 and~2.} All coordinates are constant on the classes of $K_i$. There exists a linear functional taking distinct values at all distinct points of the finite reached set: it suffices to exclude a finite union of proper hyperplanes in the space of functionals. From these values, Lagrange interpolation reproduces the indicator of each class as a polynomial in the corresponding linear reading. The indicators generate all functions in $A_i$ and are its primitive idempotents.

\textit{Item~3.} The dimension equals the number of classes.

\textit{Item~4.} The dimension of $M_i$ is bounded by the number of generators and by the dimension of $A_i$.

\textit{Item~5.} The left inequality follows from the inclusion $M_{i-1}\subseteq M_i$. When one block is added, at most $\dim E_{\ell,i}$ new linear directions appear in $M_i$.
\end{proof}

The estimate of the increment refers specifically to the affine space $M_i$ and not to the algebra $A_i$. The algebra of distinctions may be considerably larger than the linear span; in the example after Definition~\ref{p03a:d3}, $\dim M_1=2$ and $\dim A_1=3$.

The broadest class of recodings admits arbitrary bijections of the reached states that are consistent with the prefix restrictions. Such recodings preserve only which texts the state distinguishes.

\begin{lemma}[Completeness of the invariant of reached bijections]\label{p03a:t2}
Consider the families of bijections $C_i:S_i\to S'_i$ of the reached sets $S_i=X_i(\Omega)$ that are consistent with the prefix restrictions and with the labels of the texts.
\begin{enumerate}
\item A complete invariant relative to such families is the collection of relations $(K_i)_{i=1}^n$.
\item Equality of the collections $(K_i)_{i=1}^n$ of two representations is equivalent to equality of the collections $(A_i)_{i=1}^n$; therefore $(A_i)_{i=1}^n$ is also a complete invariant.
\end{enumerate}
\end{lemma}
\begin{proof}
\textit{Item~1.} A bijection preserves and reflects equality of states, whence necessity. If $K_i=K'_i$, define
\[
C_i(X_i(\omega))=X'_i(\omega).
\]
Equality of the relations guarantees that $C_i$ is well defined, injective, and surjective. For each text, both compositions through the restriction to a smaller prefix give the same target prefix. Therefore all the maps are consistent.

\textit{Item~2.} If two texts differ with respect to the relation, the indicator of one class detects this difference. Therefore equality of the relations is equivalent to equality of the spaces $A_i$.
\end{proof}

\begin{remark}[Extension to the full space]
On the full product of the coordinate spaces, a finite consistent correspondence can be extended to a two-sided causal bijection of sets, that is, a bijection that is causal together with its inverse (Definitions~\ref{ltint:p00:causality} and~\ref{ltint:p00:src:a02:def:bicausal}). On each already aligned prefix, a finite one-to-one correspondence of the next coordinates is completed to a bijection on the union of its domain and image, and outside this finite set the identity map is chosen. Successive application yields the extension. This statement does not guarantee continuity, smoothness, preservation of an arbitrary bounded domain, or realizability of the change in a given architectural profile.
\end{remark}

Equality of kernels and the extension of an isomorphism to complements belong to standard linear algebra; the restrictions of linearly invariant comparisons under full row rank are considered in \cite[Theorem~1]{p03-kornblith2019}. The relation between linear measures of representation similarity and the information accessible to linear decoding is studied in \cite[Sec.~2.2, Propositions~1--2; Sec.~3]{p03-harvey2024}; this is not a criterion for actual reading by a standard operator. In our case, entire prefix flags on a common family of labels are compared, and not a single rank or a single table.

\subsection{Marked reading interfaces}\label{p03a:a3}
Completeness of the invariant of a state relative to a broad group of recodings does not mean alignment of the computational mechanism. For such alignment, it is necessary to preserve those readings that are actually used by the subsequent computation. In this section we introduce the marking of the reading (Definition~\ref{p03a:d4}) and prove that the alignment of a reading suffices to check on texts (Lemma~\ref{p03a:l2}). Then we construct a complete invariant of the table of states together with a linear reader (Theorem~\ref{p03a:t8}); the property of extending an isomorphism on which its proof rests is isolated as Lemma~\ref{p03a:lext}.

Precisely the actual readings are considered, and not arbitrary external decoders; cf.\ \cite{p03-geiger2023,p03-godfrey2022}. The distinction between the preserved differences and the capabilities of a given family of reading operators is also considered in detail in \cite[Sec.~4--7]{p03-rosario2026}. Here, complete invariants are further constructed for specific declared actions with fixed reading coordinates.

The subsequent computation accesses the state through actual reading operators. The coordinates of the result of such a reading are given by the subsequent computation; therefore a recoding of the state must carry the reader together with the state and must not change the coordinates of its result.

\begin{definition}[Marking of the reading]\label{p03a:d4}
Let $r:S_i\to Y$ be an actual reading operator, briefly a \emph{reader}, defined on the reached arguments, and let $Y$ be the space of its result with fixed coordinates. The function of the reader observable on texts equals
\[
y=r\circ X_i.
\]
If the operator uses several live interfaces (Definitions~\ref{ltint:p00:f01} and~\ref{ltint:p00:boundary}), $S_i$ includes their joint state.

The \emph{marking of the reading} is the fixing of the reader~$r$ together with the coordinates of its result: when representations are aligned, the reader is carried along with them, and the coordinates of the result in~$Y$ do not change. Data with fixed coordinates that admissible transformations do not change are called \emph{marked}.
\end{definition}

\begin{lemma}[Alignment of the reading]\label{p03a:l2}
If a map $C_i$ aligns the representations $X_i$ and $X'_i$, then for fixed reading coordinates
\[
r'\circ C_i=r\text{ on }S_i\quad\Longleftrightarrow\quad r'\circ X'_i=r\circ X_i\text{ on }\Omega.
\]
\end{lemma}
\begin{proof}
In the forward direction we substitute $X_i(\omega)$. In the reverse direction we write any point of $S_i$ as $X_i(\omega)$ and apply the equality of functions on texts.
\end{proof}

When the coordinates of the result of the reading are changed, an aligned map on $Y$ must be given. In particular, coincidence of the dimensions of the images of the readers is not sufficient: for fixed coordinates of the result, alignment of the values themselves is required. Shared parameters, shared readers, and linked interfaces are aligned simultaneously and not independently. Equality of readings on the reached states does not prove equality of the operators on the entire domain of definition or under arbitrary interventions.

A reading preserves part of the structure of the state. Let us compare the spaces of readings of the reader and of the state, denoting
\begin{itemize}
\item $M_{\mathrm{read}}$~--- the space $M$ of Definition~\ref{p03a:d3} constructed from the observable function~$y$ instead of~$X_i$, that is, the affine hull of the unit and the coordinate functions of~$y$;
\item $A_{\mathrm{read}}$~--- the space of all functions on texts determined by the value of~$y$.
\end{itemize}
If the reading is affine on its actual input, then $M_{\mathrm{read}}\subseteq M_i$. For an arbitrary deterministic reading, $A_{\mathrm{read}}\subseteq A_i$ holds, but the analogous inclusion of affine hulls is false in general. The following criterion refers to linear tables, linear readers, and invertible linear alignments that preserve a given flag.

In the linear setting, the table of states and the reader are linear maps. The input labels form a space~$U$, and the map~$V$ stores the table of states: for example, for $U=\mathbb R^\Omega$ the column of $V$ corresponding to the label~$\omega$ is the state on the text~$\omega$. The reader~$R$ sends a state to a result with fixed coordinates. A recoding~$C$ acts on~$V$ from the left and on~$R$ by the inverse map from the right, and therefore preserves the composition~$RV$, that is, what the subsequent computation receives. The proof of completeness rests on the following property of extending an isomorphism that preserves the reading.

\begin{lemma}[Extension of an isomorphism that preserves the reading]\label{p03a:lext}
Let $\Phi$ be a finite-dimensional real space, let $R,R':\Phi\to Y$ be linear readers with the same image, let $T,T'\subseteq\Phi$ be subspaces, and let an isomorphism $c:T\to T'$ preserve the reading: $R'c=R$ on~$T$. Then there exists an invertible linear map $C:\Phi\to\Phi$ such that $C|_T=c$ and $R'C=R$.
\end{lemma}
\begin{proof}
Choose complements $U_0,U'_0$ to $T,T'$; their dimensions are equal. Set $D=R(T)=R'(T')$. The readers of the complements in the quotient $Y/D$ have the same image: from any point of the full space one can subtract its component in $T$ or $T'$ without changing the result in the quotient. Equality of the images and of the dimensions of the complements gives an invertible transport $e:U_0\to U'_0$ that aligns these two quotient readers. Therefore the difference $Ru-R'eu$ belongs to $D$. Choose a linear lift $l:D\to T$ with $Rl=I_D$ (it exists when a complement to the kernel is chosen). Then the full extension is given by the formula
\[
C(t+u)=c\bigl(t+l(Ru-R'eu)\bigr)+eu,\qquad t\in T,\ u\in U_0.
\]
It is invertible, since in the decompositions over the complements it has block triangular form with invertible diagonal blocks $c,e$. Substitution gives $R'C(t+u)=R(t+u)$ and $C|_T=c$. Thus the extension preserves precisely the given alignment and not only its class.
\end{proof}

\begin{theorem}[Complete marked flag invariant]\label{p03a:t8}
Let $U,W,Y$ be finite-dimensional real spaces, where the input labels $U$ and the output coordinates $Y$ are fixed. Let $V:U\to W$ store a table of states, and let $R:W\to Y$ be a joint linear reader. On $W$ an increasing flag $0=F_0\subseteq\cdots\subseteq F_n=W$ is given; for a causal action this is the causal flag of Definition~\ref{p03a:causalflag}, that is, $F_k$ is the suffix kernel of order $n-k$, and the admissible maps are exactly the invertible linear maps with a block lower-triangular matrix of Theorem~\ref{p03a:t1}. All invertible maps $C$ with $CF_i=F_i$ and the action $(V,R)\mapsto(CV,RC^{-1})$ are admissible.
\begin{enumerate}
\item A complete invariant is the triple
\[
\mathcal I_F(V,R)=\bigl((V^{-1}F_i)_i,(R F_i)_i,RV\bigr),
\]
where $V^{-1}F_i\subseteq U$ is the preimage of the subspace $F_i$, $RF_i\subseteq Y$ is its image under the reading, and $RV:U\to Y$ is the composition. The index $i$ runs over $0,\ldots,n$; in particular, $V^{-1}F_0=\ker V$ belongs to the invariant. Here the subspaces themselves in the fixed spaces $U,Y$ matter, and not only their dimensions.
\item In the absence of a nontrivial flag, that is, for $n=1$, we obtain $(\ker V,\operatorname{im}R,RV)$.
\end{enumerate}
\end{theorem}
\begin{proof}
\textit{Item~1.} Necessity follows directly from the formulas of the action. For sufficiency, the equality $\ker V=\ker V'$ defines an isomorphism $c:\operatorname{im} V\to\operatorname{im} V'$ by the rule $c(Vu)=V'u$. Equality of the products gives $R'c=R$ on this subspace. Equality of the preimages of the flag ensures alignment of the intersections $\operatorname{im} V\cap F_i$.

In passing from $F_{i-1}$ to $F_i$, the map already constructed is defined on $\operatorname{im} V+F_{i-1}$, and the intersection of this space with $F_i$ equals $(\operatorname{im}V\cap F_i)+F_{i-1}$. On the intersection the map preserves the reader, and $R(F_i)=R'(F_i)$ allows us to extend it to $F_i$ by Lemma~\ref{p03a:lext}. Gluing aligned isomorphisms on the sum is invertible. Induction gives the required map $C$.

\textit{Item~2.} For $n=1$ we have $V^{-1}F_0=\ker V$, $V^{-1}F_1=U$, $RF_0=0$, and $RF_1=\operatorname{im}R$, and the triple of item~1 reduces to the stated one.
\end{proof}

This proof is constructive: for a fixed order of coordinates, bases and complements can be chosen deterministically and a representative of the class can be recovered. It does not depend on the full rank of the states or of the reader. For a narrower physical group, the resulting triple is a necessary invariant; membership of the aligning map in this group is verified separately.

Joint marked diagrams, linked parameters, and fixed external coordinates are considered in more detail in Appendix~\ref{p03a:diagram}.

\subsection{Families of admissible transformations}\label{p03a:a4}

By an admissible alignment we mean below a specialization of the change of internal coordinates from Definition~\ref{ltint:p00:f06}; its compatibility with the computation is established by Theorem~\ref{ltint:p00:src:a08:thm:compatibility}. Preservation of the observation does not by itself mean alignment of all actual arrows of the diagram (Definition~\ref{p03a:dgr}). First we compare adjacent complete boundaries (Definition~\ref{p03a:d5}, Proposition~\ref{p03a:p1}). Then we consider separate families of admissible transformations: changes of channels (Section~\ref{p03a:actions}), scalar and block mixing of positions (Section~\ref{p03a:positions}), their joint action (Section~\ref{p03a:joint}), alignment of elementary diagrams (Section~\ref{p03a:granularity}), causal shifts (Section~\ref{p03a:shear}), the necessity of the reading interface (Section~\ref{p03a:reader}), and the saturation of the group of shifts (Section~\ref{p03a:saturation}). For each family, both the invariant itself and the conditions under which equality of invariants ensures an invertible alignment are essential.

First we compare the accessible affine functions on two adjacent boundaries. The affine readings of both boundaries lie in one space~$H$, so one can single out what the next boundary adds to the previous one.

\begin{definition}[Relative affine structure of adjacent boundaries]\label{p03a:d5}
For adjacent complete live boundaries $\ell-1$ and $\ell$ (Definition~\ref{ltint:p00:boundary}), set
\begin{align*}
U_i&=M_{\ell-1,i} &&\text{--- affine readings of the previous boundary},\\
V_i&=M_{\ell,i} &&\text{--- affine readings of the next boundary},\\
W_i&=U_i+V_i &&\text{--- their sum},\\
Q_i&=W_i/U_i &&\text{--- the relative space}.
\end{align*}
Here:
\begin{itemize}
\item $M_{\ell,i}$~--- the space $M_i$ of Definition~\ref{p03a:d3} constructed on the boundary~$\ell$;
\item $U_i$~--- the affinely accessible functions on the previous boundary;
\item $V_i$~--- the affinely accessible functions on the next boundary;
\item $W_i$~--- the sum of these subspaces in the common space $H$;
\item $Q_i$~--- the classes of affinely accessible functions of the next boundary up to functions accessible on the previous one.
\end{itemize}
\end{definition}

\begin{proposition}[Relative system of prefix quotients]\label{p03a:p1}
\begin{enumerate}
\item The system $(Q_i)$ is invariant under independent admissible causal affine changes of coordinates on both boundaries.
\item The inclusions $W_i\subseteq W_j$ and $U_i\subseteq U_j$ for $i\leq j$ induce natural transitions $Q_i\to Q_j$, $w+U_i\mapsto w+U_j$.
\item These transitions need not be injective.
\end{enumerate}
\end{proposition}
\begin{proof}
\textit{Item~1.} Theorem~\ref{p03a:t1} preserves both flags; the sum and the quotient by a fixed subspace are preserved.

\textit{Item~2.} The transition $w+U_i\mapsto w+U_j$ is well defined by the inclusions.

\textit{Item~3.} The kernel of the transition may be nonzero if the class of a new distinction on the smaller prefix falls into the previous hull on the larger one.
\end{proof}

\begin{remark}[Birth and disappearance of classes]\label{p03a:relmodule}
We call the system of spaces $(Q_i)$ together with the transitions of Proposition~\ref{p03a:p1} the \emph{relative module}. For the natural transition $\phi_i:Q_{i-1}\to Q_i$ we have
\[
\ker\phi_i=(W_{i-1}\cap U_i)/U_{i-1},\qquad \operatorname{coker}\phi_i=W_i/(W_{i-1}+U_i).
\]
The dimension of the cokernel is the number of classes born at step~$i$, and the dimension of the kernel is the number of classes that disappear. Consequently, the change of dimension equals the dimension of the cokernel minus the dimension of the kernel. In particular, an unchanged dimension of the relative space does not exclude simultaneous birth and disappearance of independent classes. For a one-dimensional increment of each original flag on a single text, each of these dimensions does not exceed one; the total number of births does not exceed the dimension of the ambient space. This is a special case of a relative module; its interval decomposition rests on a result of Crawley-Boevey \cite{p03-crawley2015}, but it does not specify canonical vectors inside the original space. A single-text comparison of two layers requires a common coordinate system or an explicit transfer between them and does not replace the functional invariant under independent block transformations.
\end{remark}

\begin{remark}[Completeness of a pair of flags and the number of births]
A pair of original flags $U,V$ is complete for an abstract independent action; however, the relative module $Q$ by itself is not a complete invariant of the pair. For a single text, comparing the layers requires a common channel space or a given transfer. On a common family of labeled texts, the number of new classes at a step is bounded by $\dim E_{\ell,i}$; their total number is bounded by $\dim H$ and by the sum of the dimensions of the new blocks. The first total bound follows from the fact that the dimension of each cokernel does not exceed the increment of the dimension of the increasing space $W_i$; the second, from the fact that a new class must be generated by the coordinates of the added block of the next boundary. If shifts from a common embedded space $S_i$ are admitted (here $S_i$ is the space of shifts and not the set of reached states of Definition~\ref{p03a:d2}), then after adding $S_i$ the corresponding hulls are preserved when it is fixed or explicitly transferred. For linked shifts, the entire joint image must be taken into account.
\end{remark}

If the prefix computation (Definition~\ref{p03a:d1}) is continuous, analytic, and surjective onto the full real state space, then for each maximal possible prefix rank there exists a nonzero analytic minor. Its nonzero set is open and dense. For a finite set of such conditions, their intersection is also open and dense. This saturation effect does not carry over to a finite domain of texts: there, functions on a family of labels are essential, and not a single vector or a single matrix of tokens.

For a proven common space of ambiguities $D_i\supseteq U_i$, the relative structure can be considered as $(D_i+V_i)/D_i$. The additional directions must originate from an established admissible action and not be chosen arbitrarily. When comparing quotients with different denominators, an explicit transfer is necessary.

The full algebra of functions determined by the subsequent live boundary is contained in the algebra of the previous boundary if the next boundary is computed deterministically from the previous one. This structural restriction does not identify affine accessibility with actual reading. The operational conditions of transfer will be considered in the next chapter.

\subsubsection{Channel and causal actions}\label{p03a:actions}

\paragraph{Channel transformations}\label{p03a:channel}

\emph{Channels} are the coordinates of the state space of one position, that is, the coordinates of the hidden state. A change of channels acts by one and the same map on the states of all positions and all texts.

Let $Z$ be a matrix whose columns contain the states of all compared texts and positions, placed in one and the same channel space $\mathbb R^d$. The order of the columns is fixed. One and the same channel map acts on all columns, including the jointly transformed \emph{reference vectors}, or \emph{supports}~--- marked vectors (Definition~\ref{p03a:d4}) that are transformed together with the table and are compared by their labels. When several boundaries are compared for which a single map is required, their tables are merged before the invariant is computed.

For a general linear or orthogonal change of channels, the standard criteria of linear algebra apply.

\begin{proposition}[Complete invariants of general channel actions]\label{p03a:p3}
For a table of states $Z$ and the groups of transformations listed in the first column of Table~\ref{pci:tab:channel-invariants}, the quantities of the second column are complete invariants.

\begin{center}\small
\captionof{table}{Complete invariants of the table of states $Z$ under general transformations of channel coordinates. The columns of $Z$ are labeled in a fixed way by texts and positions; $GL(d)$ and $O(d)$ denote the general linear and orthogonal groups.}\label{pci:tab:channel-invariants}
\begin{tabular}{p{0.40\linewidth}p{0.52\linewidth}}\hline
\textbf{Admissible transformation} & \textbf{Complete invariant} \\ \hline
$Z\mapsto CZ$, $C\in GL(d)$ & $\ker Z$, equivalently the row space of $Z$ \\
$Z\mapsto QZ$, $Q\in O(d)$ & $Z^T Z$ \\
$Z\mapsto tQZ$, $t>0$ & $Z^TZ/\operatorname{tr}(Z^TZ)$ for $Z\ne0$; the zero orbit separately \\
Permutations of channels & Multiset of labeled rows \\
Signed permutations & Multiset of rows up to an individual sign \\
General invertible affine map & Kernel of the matrix of column differences relative to one fixed support \\
Full affine isometry & Gram matrix of the same differences \\
\hline\end{tabular}\end{center}

\end{proposition}
\begin{proof}
\textit{General linear group.} Equality of kernels defines an isomorphism of images $Zu\mapsto Z'u$. It can be extended to an invertible linear map of the full space.

\textit{Orthogonal group.} Equality of the Gram matrices guarantees that this isomorphism is an isometry, and it extends by means of orthonormal complements. Incomplete rank is admissible.

\textit{Conformal group} $Z\mapsto tQZ$ reduces to the orthogonal one after normalization of the common scale.

\textit{Permutations and signed permutations.} These discrete branches follow from matching the rows.

\textit{Affine maps and affine isometries.} After the differences are aligned, the shift of the support is recovered separately.

This is standard linear algebra and not a new theorem on symmetries of transformers.
\end{proof}

In the orthogonal case, the full Gram matrix preserves the lengths, angles, and mutual geometry of all included vectors, including those belonging to different texts. Separate Gram matrices for each text do not in general allow one to recover a single map of channels. In the nonorthogonal branch, the fixed Euclidean geometry of the internal channels is not invariant. A metric, if used, must be transferred together with the coordinates.

\subsubsection{Scalar and block mixing across positions}\label{p03a:positions}

Mixing across positions recomputes the state of a position through the states of the preceding positions. In scalar mixing the coefficients are numbers, and one coefficient multiplies the entire state vector. In block mixing, each pair of positions has its own linear map of channels. We first consider scalar mixing (Definition~\ref{p03a:dscalar}, Lemma~\ref{p03a:lscalar}), and then the transfer of a causal flag by an orthogonal map (Proposition~\ref{p03a:p7}).

\begin{definition}[Scalar causal mixing]\label{p03a:dscalar}
In scalar causal mixing, one matrix of coefficients is applied to the vectors as a whole. For $m$ texts of length $n$ we form $M\in\mathbb R^{md\times n}$, in which the column of a position contains its states on all texts. \emph{Scalar causal mixing} is the action
\[
M\mapsto MT
\]
in the column convention. The \emph{vector-valued flag} of the table~$M$ is the collection of subspaces
\[
\mathcal L_i(M)=\operatorname{span}(M_{:1},\ldots,M_{:i}),\qquad i=1,\ldots,n.
\]
Here
\begin{itemize}
\item $d$~--- the number of channels;
\item $T$~--- an invertible upper triangular matrix of order~$n$; the upper triangular form means that the new column of position~$i$ is composed of the columns of positions $j\le i$;
\item $M_{:j}\in\mathbb R^{md}$~--- the column of position~$j$.
\end{itemize}
\end{definition}

\begin{lemma}[Completeness of the vector-valued flag]\label{p03a:lscalar}
A complete invariant of the table~$M$ relative to scalar causal mixing is the flag $(\mathcal L_i(M))_{i=1}^n$.
\end{lemma}
\begin{proof}
An action with an invertible upper triangular matrix~$T$ sends the first $i$ columns to their linear combinations in an invertible way and therefore preserves each $\mathcal L_i(M)$; this is necessity. If two such flags coincide, the next column, when the rank increases, can be aligned by a nonzero diagonal coefficient and a combination of the preceding columns; when the rank is unchanged, the diagonal coefficient can be taken equal to one. This proves completeness also for dependent columns.
\end{proof}

The full block causal action, by contrast, admits its own linear maps of channels in each permitted block. For it, the flag of function spaces from Theorem~\ref{p03a:t1} is used. The scalar vector-valued flag and the block scalar functional flag are different objects, corresponding to different groups.

The full space of the sequence has dimension $dn$. If the prefix partition is fixed, its orthogonal stabilizer in $O(dn)$ is the product of the orthogonal groups of the individual positional spaces (Remark~\ref{p03a:rpartition}). If, however, it is permitted to transfer the partition itself, an arbitrary orthogonal map aligns the labeled flag with its image but need not preserve the original positions. A complete invariant of such a problem is given by the following proposition.

\begin{proposition}[Transfer of a causal flag by an orthogonal map]\label{p03a:p7}
Let a flag $0=F_0\subseteq F_1\subseteq\cdots\subseteq F_n=V$ and labeled vectors $v_a$ be given in a Euclidean space $V$, and in a Euclidean space $V'$ of the same dimension~--- a flag $F'_i$ and vectors $v'_a$ with the same labels. Set
\[
G_i=F_i\cap F_{i-1}^{\perp},
\]
where
\begin{itemize}
\item $G_i$~--- the $i$-th \emph{graded piece} of the flag, that is, the orthogonal complement of $F_{i-1}$ in $F_i$;
\item $\Pi_i$~--- the orthogonal projector onto $G_i$;
\item $G'_i$ and $\Pi'_i$~--- the same objects for the flag $F'_i$.
\end{itemize}
An orthogonal map $Q:V\to V'$ with $QF_i=F'_i$ and $Qv_a=v'_a$ exists if and only if two conditions hold:
\begin{enumerate}
\item $\dim G_i=\dim G'_i$ for all $i$;
\item for each $i$, the Gram matrices coincide:
\[
\bigl(\langle\Pi_iv_a,\Pi_iv_b\rangle\bigr)_{a,b}=\bigl(\langle\Pi'_iv'_a,\Pi'_iv'_b\rangle\bigr)_{a,b}.
\]
\end{enumerate}
\end{proposition}
\begin{proof}
An orthogonal map that sends a flag to a flag sends $G_i$ to $G'_i$ and commutes with the projectors, whence necessity. Conversely, equality of the Gram matrices defines an isometry $\operatorname{span}\{\Pi_iv_a\}\to\operatorname{span}\{\Pi'_iv'_a\}$ by the rule $\Pi_iv_a\mapsto\Pi'_iv'_a$. Equality of the dimensions of the graded pieces allows us to extend it to an isometry $Q_i:G_i\to G'_i$ by orthonormal complements. The direct sum $Q=\bigoplus_iQ_i$ is orthogonal, sends $F_i$ to $F'_i$, and sends $v_a=\sum_i\Pi_iv_a$ to $v'_a$.
\end{proof}

Linear readers with fixed output coordinates enter the proposition through their adjoint vectors as labeled vectors. Without a metric, in the linear branch, instead of Gram matrices we use \emph{flag transporters}~--- invertible linear maps that send the flag $F_i$ to the flag $F'_i$ and labeled vectors to labeled vectors with the same labels.

\subsubsection{Joint transformation of channels and positions}\label{p03a:joint}

Changes of channels and mixing of positions can be applied simultaneously. Then one and the same channel map acts on all positions and texts, and one and the same mixing matrix acts on all channels, and the invariant must take both links into account at once.

\begin{definition}[Joint channel-positional action]\label{p03a:djoint}
Let all pairs $C\in G\subseteq GL(d)$, $T\in B_n$ be permitted, and let the action on the tables $M$ of Definition~\ref{p03a:dscalar} be given by the formula
\[
M'=(I_m\otimes C)MT.
\]
Here
\begin{itemize}
\item $G$~--- the permitted group of channel maps;
\item $B_n$~--- the group of invertible upper triangular matrices of order~$n$;
\item $I_m\otimes C$~--- the block diagonal matrix that applies the channel map $C$ to the state of each of the $m$ texts.
\end{itemize}
\end{definition}

For the orthogonal case, a bound on the length of words will be needed. A \emph{word} of length~$k$ in a family of matrices is a product of $k$ matrices of the family, taken in any order and with repetitions. The bound is given by the formulas
\[
\begin{aligned}
 m_d&=2d,\\
 L(d)&=\min\Bigl(2d^2-1,\ \lfloor 2m_d\log_2 m_d+4m_d\rfloor,\\
 &\qquad\lfloor 2m_d\log_2 m_d+2m_d-4\rfloor,\\
 &\qquad\lfloor 2m_d\log_2 m_d-2m_d\log_2\log_2 m_d+5m_d\rfloor\Bigr).
\end{aligned}
\]
Here $m_d$ is the order of the matrices to which the word-length estimates are applied in the proof (Appendix~\ref{p03a:joint-channel-position-proof}); the first expression under the minimum is the quadratic bound, and the others are stronger estimates from the same proof. For an orthogonal group we use
\begin{itemize}
\item $P_i$~--- the orthogonal projector onto $\mathcal L_i(M)$;
\item $P_i^{ab}\in\mathbb R^{d\times d}$~--- the block of $P_i$ corresponding to texts $a$ and $b$.
\end{itemize}

\begin{theorem}[Joint channel-positional classification]\label{p03a:t7}
\begin{enumerate}
\item For an arbitrary group $G\subseteq GL(d)$, two tables are equivalent if and only if there exists a single map $C\in G$ for which
\[
\mathcal L_i(M')=(I_m\otimes C)\mathcal L_i(M)\quad\text{for all }i.
\]
\item For $G=O(d)$, two tables are equivalent if and only if the traces of all words of length at most $L(d)$ in the family of the blocks $P_i^{ab}$ and their transposes coincide; the family is ordered by the indices $(i,a,b)$, and the traces are compared for words composed of blocks with the same indices.
\end{enumerate}
In the presence of supports $E$, the condition $CE=E'$ is added in the first item, and in the second the matrices $e_ae_b^{\top}$ of the reference vectors are added; here the columns of the matrix $E$ are the reference vectors $e_a$.
\end{theorem}

In the orthogonal case, the flag criterion reduces the problem to simultaneous similarity of blocks of projectors. The proof, including the passage from equality of traces to a real orthogonal transformation and the estimate of the length of words, is given in Appendix~\ref{p03a:joint-channel-position-proof}. The map $C$ of the first item, which sends all prefix hulls of one table to the hulls of the other, will be called a \emph{joint transporter}.

For channel width $d=1000$, the quadratic bound equals $1\,999\,999$, the Shitov estimate gives $51\,863$, and the Sprung estimate lowers the upper bound to $40\,043$. Independent spectra of individual blocks do not replace the joint invariant. If $C$ and $T$ are linked by additional constraints, the permitted set of pairs cannot be replaced by the full direct product; for several linked boundaries, all the equations hold simultaneously.

For the full group $GL(d)$, the first item gives a constructive test. Let
\begin{itemize}
\item $B_i$~--- a matrix whose columns form a basis of the space $\mathcal L_i$;
\item $N'_i$~--- a matrix whose kernel equals $\mathcal L'_i$.
\end{itemize}
When the dimensions coincide, one must solve the linear system
\[
N'_i(I_m\otimes C)B_i=0,\qquad CE=E',
\]
and find an invertible matrix $C$ in its solution set. If the solutions form an affine space $C_0+\sum_j t_j C_j$, an invertible element exists if and only if the determinant of this matrix is not identically the zero polynomial. For exact coefficients, this is a finite test. There is no complete invariant analogous to the second item for the full linear group; the reason is established in Theorem~\ref{p03a:t14}.

\subsubsection{Granularity of the computation graph}\label{p03a:granularity}

The alignment of an elementary diagram (Definition~\ref{p03a:dgr}) must preserve every arrow, including addition in a residual connection. The following proposition shows that this requirement alone makes the aligning maps affine.

\begin{proposition}[Affine rigidity of independent addition]\label{p03a:p5}
Let three continuous invertible maps $C_x,C_y,C_z$ align addition on the full product of independent arguments:
\[
C_y(x+z)=C_x(x)+C_z(z)\quad\text{for all }x,z.
\]
\begin{enumerate}
\item These maps are affine and have one and the same invertible linear part.
\item The shift of $C_y$ equals the sum of the shifts of $C_x,C_z$.
\end{enumerate}
\end{proposition}
\begin{proof}
The substitutions $x=0$ and $z=0$ reduce the three maps without constant terms to one continuous additive function; the substitution $x=z=0$ gives item~2. By the classical solution of the Cauchy equation, this function is linear. Invertibility gives nondegeneracy. This proves item~1.
\end{proof}

If, however, the arguments are linked by an actual computation $z=f(x)$, equality is required only along this graph, and the above proof is not applicable. The nonlinear shifts from Theorem~\ref{p03a:t5} may be realizable alignments of entire blocks but may fail to extend to elementary diagrams with independent addition. For a nonzero bounded nonconstant shift, this is a strict difference: an affine map with bounded deviation from the identity has constant deviation. Consequently, refining the granularity of the diagram changes the class of admissible actions. One must distinguish a coordinate action, the alignment of elementary operators, the alignment of entire blocks, and a mere coincidence of the external function.

\subsubsection{Causal shifts and the full quotient}\label{p03a:shear}

The proofs of this and the following sections are valid not for arbitrary operators of the profile but under conditions that are declared in advance. Such conditions receive a common name.

\begin{definition}[Contract]\label{p03a:contract}
A \emph{contract} is an explicitly declared condition on the operators of the profile on which a proof relies.
\end{definition}

A sufficient operator contract for the free choice of coefficients is established in Proposition~\ref{p03a:p2} and Lemma~\ref{p03a:l4} of Appendix~\ref{p03a:coeff}. When this contract holds, one can study shifts that do not change the reference positions.

A causal shift adds to the state of a late position a correction computed from the states of the first few positions; these positions themselves do not change. The correction is compensated at the next step, so the external computation is preserved while the table of late states changes. To formulate the invariant, we fix a finite labeled family of texts and denote:
\begin{itemize}
\item $v:E\to\mathbb R^r$~--- the common local map of Proposition~\ref{p03a:p2};
\item $H_*$~--- the table of reference differences $v(x_j)-v(x_1)$, $2\le j\le k$, over all labels;
\item $Z_i$~--- the table of states of a late position $i>k$;
\item $\Pi$~--- the orthogonal projector onto $\ker H_*$ in the space of labels.
\end{itemize}

\begin{theorem}[The group of causal shifts and its complete invariant]\label{p03a:t5}
Let the first $k$ positions serve as fixed \emph{reference positions}, whose states do not change, and let the late positions admit corrections
\[
p_i(x)=\sum_{j=2}^k B_{ij}\bigl(v(x_j)-v(x_1)\bigr),\qquad i>k,
\]
with $p_i=0$ for $i\leq k$, where $B_{ij}:\mathbb R^r\to E$ are the linear coefficients of the correction. The freedom of the indicated coefficients in the declared profile, preservation of the admissible domain, and the possibility of an independent compensating correction at the next step are assumed.
\begin{enumerate}
\item The maps $g_B(x)=x+p_B(x)$, where $p_B$ is the correction with coefficients $B=(B_{ij})$, form an action of the additive group of coefficients, possibly with a kernel:
\[
g_B\circ g_C=g_{B+C},\qquad g_B^{-1}=g_{-B}.
\]
\item For fixed supports and reader, the late tables $(Z_i)_{i>k}$ and $(Z'_i)_{i>k}$ are carried into each other by this action if and only if
\[
Z_i\Pi=Z'_i\Pi\quad\text{for all }i>k.
\]
\end{enumerate}
\end{theorem}
\begin{proof}
\textit{Item~1.} The reference states do not change, hence $p_B(g_C(x))=p_B(x)$. Substitution gives the composition and the inverse map, and two successive steps with opposite coefficients preserve the external computation on the common admissible domain.

\textit{Item~2.} On the family, the action has the form $Z_i\mapsto Z_i+D_iH_*$, where for free $B_{ij}$ the matrix $D_i$ is arbitrary. Since $H_*\Pi=0$, the projections $Z_i\Pi$ are invariant. Conversely, if $Z_i\Pi=Z'_i\Pi$, each row of the difference $Z'_i-Z_i$ is orthogonal to $\ker H_*$ and therefore lies in the row space of $H_*$, that is, $Z'_i-Z_i=D_iH_*$ for some $D_i$. Incomplete rank and a zero row space are admissible.
\end{proof}

For linked constraints on the coefficients, one must store the entire joint image of the admissible shifts and not its independent positional projections.

A causal shift preserves the distinguishability relations but may change the affine hull. The following corollary shows this on three points of one line.

\begin{corollary}[The affine hull is not universal]\label{p03a:c2}
Let the following hold for a scalar local reading at three points $0,e,2e$:
\[
f(2)-f(1)\ne f(1)-f(0),\qquad f(t)=v(te),
\]
where $e\in E$ is a fixed direction. Consider texts made of three such states, that is, texts of length~3 whose positions have the states $t_1e,t_2e,t_3e$ with $t_j\in\{0,1,2\}$. The admissible shift of the late position in an independent direction $u$ gives
\[
x'_3=t_3e+u\bigl(f(t_2)-f(t_1)\bigr)
\]
with the first two positions unchanged.
\begin{enumerate}
\item The original affine hull has dimension 4, and after the shift~--- 5.
\item The relations $K_i$ and the algebras $A_i$ are preserved.
\item The affine hulls coincide after adding the proven space of shifts.
\item The class of $t_3$ remains nonzero modulo this space and the constants.
\end{enumerate}
\end{corollary}
\begin{proof}
\textit{Item~1.} The function $f(t_2)-f(t_1)$ does not belong to the hull of $1,t_1,t_2,t_3$: it suffices to fix $t_1=t_3=0$ and successively choose $t_2=0,1,2$. The independent directions $e,u$ allow us to obtain it and $t_3$ by separate linear readings. This gives the stated dimensions.

\textit{Item~2.} The shift is invertible and consistent with the prefixes, hence it preserves $K_i$ and $A_i$.

\textit{Item~3.} The difference of the affine hulls belongs to the space of admissible reference shifts that do not depend on $t_3$; after this space is added, the hulls coincide.

\textit{Item~4.} The nonzero class follows from the independence of $t_3$ from the supports.
\end{proof}

Consequently, $M_i$ cannot be regarded as an invariant of all nonlinear physical transformations. Sufficient conditions for the realization of this shift are established in Appendices~\ref{p03a:r2}--\ref{p03a:r3}.

\begin{example}
A linear nonorthogonal cross-positional example is obtained as follows. If a causal linear operator $A$ with $A^2=0$ and a nonzero strictly lower block is admissible, then $G_t=I+tA$ gives an invertible group $G_sG_t=G_{s+t}$. For $t\ne0$ and $A\ne0$ it is nonorthogonal, since $G_t^m x=x+mtAx$ is unbounded for $Ax\ne0$. The realizability of such an operator is verified separately, in Appendix~\ref{p03a:r5}.
\end{example}

\subsubsection{Necessity of the reading interface}\label{p03a:reader}

The shifts of Section~\ref{p03a:shear} show why a compatible reading interface must be preserved when states are compared: without it, the alignment relation between tables may lose transitivity. The values of readers are compared on inputs chosen in advance.

\begin{definition}[Probe]\label{p03a:probe}
\emph{Probes} are the inputs on which the values of readers are compared (Definition~\ref{p03a:d4}).
\end{definition}

The values of a one-dimensional linear reader on $d$ probes form a row of length~$d$.

\begin{theorem}[Necessity of preserving the reading interface]\label{p03a:t6}
Let the fixed supports be separated by the permitted one-dimensional linear reading operators in such a way that, on $d\geq2$ probes, two of them give the rows $e_1^T$ and $e_2^T$. Let free output directions and the compensable shifts of Theorem~\ref{p03a:t5} be available. Then, at the level of the late tables alone, the relation ``there exist one aligned one-dimensional reader and one admissible shift'' may be nontransitive.
\end{theorem}
\begin{proof}
For the same supports and an unchanged external result, consider three reachable late tables
\[
Z_A=e_1e_1^T,\qquad Z_B=0,\qquad Z_C=e_2e_2^T.
\]
The tables $Z_A$ and $Z_B$ are aligned through the first reader, and $Z_B$ and $Z_C$~--- through the second. The difference of the tables $Z_C-Z_A$ has rank 2, whereas the change for a single one-dimensional reader has rank at most 1. For common fixed supports containing zero and a basis, a general linear (or affine) map that preserves all supports is the identity. Therefore the stated one-step transition between $Z_A$ and $Z_C$ is impossible.
\end{proof}

This is not a statement about nontransitivity of an actual group of transformations. The lost transitivity refers to a projection of the relation in which the compatible reader is forgotten. No equality of the value of an invariant can describe such a nontransitive relation exactly, since equality of values is transitive. The possible correct solutions are to preserve the compatible reading interface (or a provably sufficient space of its rows) or to pass explicitly to another action generated by compositions of permitted shifts. A realization example is given in Appendix~\ref{p03a:r4}.

In the given example, the supports contain zero and the basis $E$, and on the probes two admissible readers give the rows $e_1^T,e_2^T$. The first condition is required when a general change of channel coordinates is simultaneously permitted. When only shifts with a fixed reader are compared, it is not required. The rank obstruction does not apply to the group generated by compositions of all readers.

\subsubsection{Saturation of the group of shifts}\label{p03a:saturation}

When linear transformations are composed with shifts, the admissible space of translations may increase: the conjugation of a shift by a linear map again gives a shift, now by a different vector.

\begin{proposition}[Saturation under a causal linear action]\label{p03a:p4}
Let $A\subseteq H^n$ be the space of joint shifts, and let $G\subseteq B$ be a permitted group of invertible lower triangular matrices on positions. Here
\begin{itemize}
\item $H^n$~--- the space of tuples $m=(m_1,\ldots,m_n)$ of functions on texts, by positions;
\item $B$~--- the group of all invertible lower triangular matrices of order~$n$, acting on tuples by positions;
\item $\tau_a(m)=m+a$~--- the shift by $a\in A$;
\item $\operatorname{pr}_j$~--- the projection of a tuple onto its $j$-th component.
\end{itemize}
\begin{enumerate}
\item The group generated by $G$ and the shifts $\tau_a(m)=m+a$ contains the space of translations
\[
A_{\mathrm{sat}}=\operatorname{span}\{Ba:B\in G,\ a\in A\}.
\]
\item For the full lower triangular group $B$, it equals $D_1\times\cdots\times D_n$, where $D_i=\sum_{j\leq i}\operatorname{pr}_j A$.
\end{enumerate}
\end{proposition}
\begin{proof}
\textit{Item~1.} The first formula follows from the conjugation $B\tau_aB^{-1}=\tau_{Ba}$.

\textit{Item~2.} For the full group, every matrix unit $E_{ij}$ with $j\leq i$ belongs to the linear span of the invertible lower triangular matrices. Applying $E_{ij}$ selects the $j$-th component of the shift into the $i$-th position. This gives the whole product $D_i$; the reverse inclusion follows from causality.
\end{proof}

Here it is assumed that all generators are permitted in one and the same action on a common domain. If this is not proven for the parameters of a transformer, the saturation is an abstract group and not a proven physical symmetry.

After saturation, the denominators, that is, the subspaces $D_i$ by which the quotients are taken, are fixed, and the action has a complete invariant.

\begin{proposition}[Shifts with nested denominators]\label{p03a:p12}
Let $D_1\subseteq\cdots\subseteq D_n\subseteq H$ be fixed subspaces, and let the action on the tuples $m=(m_1,\ldots,\allowbreak m_n)\in H^n$ be given by the formula
\[
m'_i=\sum_{j\le i}B_{ij}m_j+f_i,
\]
where $(B_{ij})$ is an invertible lower triangular scalar matrix and $f_i\in D_i$. The tuples $m$ and $m'$ lie in one orbit if and only if
\[
D_i+\operatorname{span}(m_1,\ldots,m_i)=D_i+\operatorname{span}(m'_1,\ldots,m'_i)\quad\text{for all }i.
\]
\end{proposition}
\begin{proof}
Denote the left-hand sides by $F_i$ and the right-hand sides by $F'_i$. The action maps $F_i$ to the subspace $F_i$, and the inverse action of the same form returns it, whence necessity. Conversely, let $F_i=F'_i$ for all $i$, and set $G_i=D_i+\operatorname{span}(m_1,\ldots,m_{i-1})$. From $D_{i-1}\subseteq D_i$ and $F_{i-1}=F'_{i-1}$ it follows that $G_i=D_i+\operatorname{span}(m'_1,\ldots,m'_{i-1})$. Then $F_i=G_i+\mathbb Rm_i$ and $F'_i=G_i+\mathbb Rm'_i$. If $m_i\in G_i$, then $m'_i\in G_i$ as well, and one can take $B_{ii}=1$, since $m'_i-m_i\in G_i$. If $m_i\notin G_i$, then $m'_i\notin G_i$ and $m'_i=B_{ii}m_i+g$ with $B_{ii}\ne0$ and $g\in G_i$. In both cases $g$ decomposes into a combination of $m_1,\ldots,m_{i-1}$ and an element $f_i\in D_i$, which defines the $i$-th row of the matrix with a nonzero diagonal entry.
\end{proof}

If the observable components of the state are transformed simultaneously, their corresponding complete invariants are added. If the shifts are linked and saturation is not permitted, then instead of this formula one uses $BA=A$ and $m'-Bm\in A$ with nonzero diagonals of $B$. For the full stabilizer group of $A$, these conditions, apart from the diagonal inequalities, are linear. This preserves the original links.

Joint spaces of shifts, special fiber groups, and alignment with channel transformations are given in Appendices~\ref{p03a:shifts}--\ref{p03a:jointapp}.

\subsection{Regularity and the limits of classification}\label{p03a:a5}
An algebraic alignment may be discontinuous. Therefore we separate the invariants of reached states from the invariants of maps on the full domain and establish which additional conditions ensure a continuous or smooth alignment. First we prove a general topological obstruction (Lemma~\ref{p03a:t9}). Then we consider the full domain of internal states (Section~\ref{p03a:fullstates}), the two-sided comparison of domains and readers (Section~\ref{p03a:tree}), differential and locally algebraic invariants (Section~\ref{p03a:diff}), and the joint regularity of parametric actions (Section~\ref{p03a:lift}).

The completeness of an algebraic invariant says nothing yet about its continuity. To pass to stable analysis, one must separate the topological properties of the orbits themselves from the choice of a representative.

\begin{lemma}[Obstruction to a continuous complete classification]\label{p03a:t9}
If one orbit has a point of another orbit in its closure, then a continuous invariant on the space under consideration with values in a Hausdorff space cannot distinguish these orbits.
\end{lemma}
\begin{proof}
The invariant is constant on the first orbit, and by continuity also on its closure.
\end{proof}

This is a general topological fact about orbits.

\begin{example}
For causal scalar mixing (Definition~\ref{p03a:dscalar}), it suffices to permit $T=tI$, $t>0$. A nonzero table $M$ and the zero table have different orbits, since invertible maps preserve rank, but $tM\to0$ as $t\to0$. Therefore, by Lemma~\ref{p03a:t9}, there is no global continuous complete invariant if both tables belong to the domain under consideration.
\end{example}

For a compact group, a bounded rank stratum, or a domain without zero, this conclusion does not carry over: the orbits of a compact group are closed.

\subsubsection{The full domain of internal states}\label{p03a:fullstates}

So far, part of the invariants was constructed on the reached states of texts. To compare full operators, consider prefix computations (Definition~\ref{p03a:d1}) $P,Q:W\to W$ on the full real space $W$. Suppose that they are continuous, surjective, and are \emph{quotient maps} in the topological sense: a set in the target space is open if and only if its full preimage is open. In particular, this holds for continuous proper surjections between Euclidean spaces.

\begin{theorem}[Complete topological invariant of a prefix computation]\label{p03a:t10}
Under the stated conditions, equality of the relations $P(x)=P(y)$ and $Q(x)=Q(y)$ on all input pairs is equivalent to the existence of a unique homeomorphism $C:W\to W$ such that $Q=CP$.
\end{theorem}
\begin{proof}
Equality of the relations defines a bijection $C(Px)=Qx$ on the entire target space. It is continuous, since $P$ is a quotient map and $Q$ is continuous. Similarly, its inverse map is continuous. Surjectivity gives uniqueness.
\end{proof}

The conditions of the theorem hold for residual steps with a bounded increment, that is, for steps of the form $x\mapsto x+p(x)$ with a bounded function~$p$.

\begin{proposition}[Residual step with a bounded increment]\label{p03a:p8}
Let $p:\mathbb R^D\to\mathbb R^D$ be continuous and bounded, $P(x)=x+p(x)$, and
\[
\|p\|_\infty=\sup_x\|p(x)\|.
\]
\begin{enumerate}
\item The map $P$ is a proper continuous surjection and, consequently, a quotient map.
\item A finite composition of such steps again has this form.
\item If $P=I+p$ and $Q=I+q$ have the same equality relations, the homeomorphism $C$ of Theorem~\ref{p03a:t10} satisfies
\[
\|C(z)-z\|\le\|p\|_\infty+\|q\|_\infty\quad\text{for all }z.
\]
\end{enumerate}
\end{proposition}
\begin{proof}
\textit{Item~1.} From $\|P(x)\|\ge\|x\|-\|p\|_\infty$ the preimage of a bounded set is bounded and the preimage of a closed set is closed, hence $P$ is proper. For a given $y$, the map $x\mapsto y-p(x)$ sends the closed ball of radius $\|p\|_\infty$ centered at $y$ into itself; by Brouwer's theorem it has a fixed point $x$, and $P(x)=y$. A proper continuous map between Euclidean spaces is closed, and a closed continuous surjection is a quotient map.

\textit{Item~2.} The composition $(I+q)\circ(I+p)=I+\bigl(p+q\circ(I+p)\bigr)$ has a bounded increment.

\textit{Item~3.} For $z=P(x)$ we have $C(z)-z=Q(x)-P(x)=q(x)-p(x)$.
\end{proof}

Surjectivity of a residual step with a continuous bounded normalization, including for sequences, is established by Jiang and Haghtalab \cite[Theorems~3.1--3.2, Appendix~A]{p03-jiang2025}; here it is used for the criterion of fiber alignment.

\begin{remark}[Prefix consistency and chains of blocks]
If both models have prefix consistent computations on all lengths (Definition~\ref{ltint:p00:prefix}), equality of the relations on all lengths makes it possible to cancel the surjective prefix maps in the truncation equations. Therefore $C$ and its inverse are causal and prefix consistent. Equality on a finite sample of texts is not sufficient.

For two chains of blocks with prefix computations $P_l,Q_l$ and fixed external states, a full alignment of all blocks exists if and only if all internal equality relations coincide and the final functions satisfy $P_L=Q_L$ on the entire domain. Indeed, the constructed maps $C_l$ satisfy $G_lC_{l-1}P_{l-1}=C_lF_lP_{l-1}$, where $F_l$ and $G_l$ are the blocks with number~$l$ of the first and the second chain; surjectivity allows us to cancel $P_{l-1}$. This is a criterion for a broad pairwise alignment of blocks and not a classification of all admissible parametric transformations.
\end{remark}

When all prefixes are invertible, the equality relations are diagonal, and $C_l=Q_lP_l^{-1}$. Therefore, for invertible prefixes this broad class of alignments does not distinguish the intermediate structures of models with the same full terminal map; this is an equivalence relative to the chosen action and not a disappearance of differences in the computations themselves. Invertibility of a residual step is ensured by two conditions.

\begin{proposition}[Invertibility of a residual step]\label{p03a:p9}
Let $P(x)=x+p(x)$ on $\mathbb R^D$.
\begin{enumerate}
\item If $p$ is Lipschitz with constant $\kappa<1$, then $P$ is a homeomorphism, and $(1-\kappa)\|x-y\|\le\|P(x)-P(y)\|\le(1+\kappa)\|x-y\|$.
\item If $p$ is bounded and real-analytic, and the symmetric part of $I+Dp(x)$ is positive semidefinite for all $x$, then $P$ is a homeomorphism, not necessarily a diffeomorphism.
\end{enumerate}
\end{proposition}
\begin{proof}
\textit{Item~1.} The two-sided estimates follow from the triangle inequality, and surjectivity from the Banach fixed point theorem for the contraction $x\mapsto y-p(x)$.

\textit{Item~2.} By Proposition~\ref{p03a:p8}, the map $P$ is a proper surjection, and it suffices to prove injectivity. Let $P(x)=P(y)$ with $x\ne y$, and $u=y-x$. The function $\varphi(t)=\langle P(x+tu),u\rangle$ is analytic, and $\varphi'(t)=\langle(I+Dp(x+tu))u,u\rangle\ge0$. From $\varphi(0)=\varphi(1)$ and the monotonicity of $\varphi$, it is constant on $[0,1]$, and by analyticity on the whole line. But $\varphi(t)=\langle x,u\rangle+t\|u\|^2+\langle p(x+tu),u\rangle\to\infty$ as $t\to\infty$, since $p$ is bounded. The contradiction proves injectivity. A continuous proper bijection is closed and therefore is a homeomorphism. The example of a map from Appendix~\ref{p03a:r6} satisfies the conditions of the second item and has zero derivative at zero, so the inverse map is not differentiable.
\end{proof}

The condition of strict contraction of the residual increment and the estimate of the inverse map are known from \cite[Theorem~1, Lemma~2]{p03-behrmann2019}. The second item admits singular steps whose derivative degenerates.

\subsubsection{Two-sided comparison of domains and readers}\label{p03a:tree}

If surjectivity of the prefixes is absent but the full domain of states is declared together with the actual reading, a more general invariant is constructed as a labeled prefix tree. The full admissible states of prefixes of different lengths form a tree: the parent of the state of a prefix of length~$n$ is its restriction to length $n-1$. For a vertex $z$, we store the set of input labels that fall into $z$, the value of the full declared reading at $z$, and the types of its child subtrees with their cardinal multiplicities. The type is defined by recursion from the leaves to the root. For finite height, equality of the root types is necessary and sufficient for the existence of a bijection of trees that preserves these labels: for each type of children, a bijection is chosen and the subtrees are aligned recursively. For a marked state, an additional invariant is the path of types from the root to it. This generalizes a known approach to the isomorphism of labeled trees \cite{p03-colbourn1981}; for arbitrary cardinalities of the levels, this is a mathematical criterion and not a finite algorithm.

Even an identical set of reached states with one and the same external result does not determine the full reading outside this set. Suppose that, with a single reached point $a$, two readings coincide; one is injective on the full space and the other identifies $a,b$. They cannot be aligned by an invertible recoding with a fixed output. The actual collision operator $F$ of Theorem~\ref{p03a:t4}, that is, an operator that sends two distinct states to one, provides such a witness if the first reading is the identity, the second is $F$, and the input table reaches only $a$. Hence the need to distinguish a finite textual problem from a full operator problem.

For finite depth, the recursive invariant of a labeled tree is used. The classical algorithms for tree isomorphism \cite{p03-colbourn1981} refer to finite trees; here, cardinal multiplicities and readings on the full domain are also preserved.

\begin{lemma}[Complete two-sided invariant for a nonsurjective formation]\label{p03a:l5}
For each length $n$, let the following be given:
\begin{itemize}
\item $P_n:X_n\to Z_n$~--- the formation of the state;
\item $R_n:Z_n\to Y_n$~--- the full declared reading.
\end{itemize}
The full admissible states form a prefix tree of depth at most $N$; the root is unique. For fixed input and output labels, define the type of a vertex recursively:
\[
a(z)=(P_n^{-1}(z),R_n(z)),
\]
\[
t(z)=\left(a(z),\left\{\left(u,\operatorname{card}\{w:\operatorname{parent}(w)=z,\ t(w)=u\}\right)\right\}_{u\text{ --- type of a child}}\right).
\]
Here
\begin{itemize}
\item $P_n^{-1}(z)$~--- the set of inputs whose state equals $z$;
\item $a(z)$~--- the label of the vertex: the preimage and the value of the reading;
\item $\operatorname{parent}(w)$~--- the parent of the vertex $w$ in the tree;
\item $t(z)$~--- the type of the vertex: its label and the number of children of each type.
\end{itemize}
The root type is the same if and only if there exist two-sided bijections $C_n$ on the full domains, consistent with the truncations, for which
\[
P'_n=C_nP_n,
\]
\[
R'_nC_n=R_n.
\]
\end{lemma}
\begin{proof}
An alignment preserves the labels and the cardinalities of the families of children of each type. Therefore the types are equal, by induction from the leaves to the root. Conversely, equality of the root types allows us to choose, for each type of child, a bijection of the corresponding equinumerous families and to extend it recursively to depth $N$. Preservation of the exact sets of preimages and of the value of the reading gives both equalities, including the reading on unreachable states. The types along the path from the root completely determine the orbit of a marked vertex; for this purpose, the matching of its path is prescribed in the recursive bijection. The argument rests on the recursive classification of labeled rooted trees.
\end{proof}

For infinite levels, exact cardinal multiplicities and choice are used, but no finite algorithm is promised. For several complete boundaries (Definition~\ref{p03a:d1}) on which states are compared, the actual interlayer arrows must be preserved simultaneously: independent trees are not a sufficient invariant of the entire computation. If the formation is fixed, an automorphism fixes every reached state.

\subsubsection{Differential and locally algebraic invariants}\label{p03a:diff}

In this section the alignment is required to lie in a given regularity class. First the regularity of an alignment is described through spaces of functions of the prefix computation (Theorem~\ref{p03a:t11}, Proposition~\ref{p03a:p10}). Then we show that the ranks and kernels of derivatives are insufficient for this (Section~\ref{p03a:rank}), and we introduce the ideals of fibers (Definition~\ref{p03a:d7}, Theorem~\ref{p03a:t12}).

\paragraph{Regularity of the alignment}\label{p03a:reg}

\begin{theorem}[Functional criterion of regularity]\label{p03a:t11}
Let $P,Q$ be surjections onto the same finite-dimensional space. For $r=0,1,2,\ldots,\infty$ or the real-analytic class, define
\[
\mathcal A_r(P)=\{h\circ P:h\text{ has regularity }r\}.
\]
\begin{enumerate}
\item The equality $\mathcal A_r(P)=\mathcal A_r(Q)$ is equivalent to the existence of an alignment $Q=CP$ such that both $C$ and its inverse have the stated regularity.
\item For this equality, it suffices to verify that the coordinates of $Q$ belong to the space of functions of $P$ and the coordinates of $P$ belong to the space of functions of $Q$.
\end{enumerate}
\end{theorem}
\begin{proof}
\textit{Item~1.} Each coordinate of $Q$, when the classes are equal, has the form $h_j\circ P$. This defines a map $C$ of the required class. The inverse construction from the coordinates of $P$ gives a map $D$, and surjectivity ensures $DC=CD=I$. Necessity is obtained by compositions with $C,C^{-1}$.

\textit{Item~2.} The construction of the maps $C$ and $D$ in item~1 uses only the coordinates of $Q$ as functions of $P$ and the coordinates of $P$ as functions of $Q$.
\end{proof}

If both maps are proper surjections, the continuous branch reduces to Theorem~\ref{p03a:t10}. The metric variant is also exact: $C$ is $L$-Lipschitz if and only if $\|Q(x)-Q(y)\|\le L\|P(x)-P(y)\|$ for all pairs of inputs; for the inverse map, the reverse inequality is used. On fibers that have a regular preimage, the smoothness of the alignment is verified through a local section by the inverse function theorem. If every target image has a regular preimage under both maps, we obtain a smooth alignment in both directions; global injectivity is not required.

For polynomial readings of bounded degree on the full space, the criterion is more rigid.

\begin{proposition}[Rigidity of polynomial readings]\label{p03a:p10}
Let $P,Q:\mathbb R^D\to\mathbb R^m$ be surjections, $p\ge1$, and
\[
\mathcal A^{\le p}(P)=\{h\circ P:\ h\text{ --- a polynomial of degree at most }p\}.
\]
The equality $\mathcal A^{\le p}(P)=\mathcal A^{\le p}(Q)$ holds if and only if $Q=CP$ for an invertible affine map $C$.
\end{proposition}
\begin{proof}
Sufficiency follows from the fact that the composition of a polynomial with an affine map is a polynomial of degree not greater. Necessity. The coordinates of $Q$ lie in $\mathcal A^{\le p}(P)$, hence $Q=C\circ P$ for a polynomial map $C$ of degree at most $p$; symmetrically $P=C'\circ Q$, and by surjectivity $C'C=CC'=I$. For a linear functional $\lambda$, the function $(\lambda\circ Q)^p$ belongs to $\mathcal A^{\le p}(Q)=\mathcal A^{\le p}(P)$, that is, $(\lambda\circ C)^p\circ P=g\circ P$ for a polynomial $g$ of degree at most $p$. By surjectivity of $P$, the polynomials $(\lambda\circ C)^p$ and $g$ coincide on $\mathbb R^m$, and hence coincide as polynomials. It follows that $p\deg(\lambda\circ C)\le p$, and each coordinate of $C$ is affine.
\end{proof}

On a finite table of states, the power criterion degenerates: every function on a finite set of points is a polynomial of bounded degree. Therefore the full domain is essential here.

\begin{remark}[Dual description of the full diagram]
For a Euclidean vertex, we consider the algebra of functions of class $r$ with all finitary operations of composition of this class, including the constants. A homomorphism that preserves these operations is determined by the images of the coordinates: for a function $f$, its image is obtained by applying the operation $f$ to the images of the coordinates. Consequently, such a homomorphism is a pullback of functions along a recovered map of the space. This is a known apparatus of algebras of smooth functions (Joyce \cite{p03-joyce2011}); an ordinary arbitrary ring homomorphism is not substituted here for the stated contract.

For two prefixes $P,Q$ from a common input space with injective pullback operations $P^*,Q^*$, equality of their images allows us to construct an isomorphism $(P^*)^{-1}Q^*=C^*$ and thereby recover $Q=CP$. When the full terminal result and these subalgebras are equal on all boundaries, the alignment of the coarse diagram (Definition~\ref{p03a:dgr}) is recovered: equality of the compositions with the preceding prefix allows us to cancel its pullback by injectivity. All arrows, prefix restrictions, and fixed external labels must belong to the declared class and be preserved. This is not a classification of arbitrary topological spaces by their rings of functions.
\end{remark}

\paragraph{Insufficiency of the rank and kernel of the derivative}\label{p03a:rank}

If $Q=CP$ with $C$ a diffeomorphism of class $C^1$, then $DQ(x)=DC(P(x))DP(x)$. Consequently, the ranks and kernels of $DP(x),DQ(x)$ coincide. The converse is false, even when all fibers are equal, as the following example shows.

\begin{example}
Consider an analytic homeomorphism $H:\mathbb R\to\mathbb R$ that has a leading term of degree three at zero, a nonzero derivative away from zero, and $H(0)=0$. Then $P=H$, $Q=H\circ H$ are injective, their derivatives have the same kernels and ranks everywhere, but the unique aligning map $C=H$ does not have a differentiable inverse at zero. In the chains $(H,I,H)$ and $(H,H,I)$ the terminal function is the same, and the second boundary exhibits the stated obstruction. A realizable smooth operator satisfying this contract is given in Appendix~\ref{p03a:r6}. This is not a consequence of insufficient dimension of the model: the obstruction is related to local regularity.
\end{example}

\paragraph{Ideals of fibers}\label{p03a:ideals}

For smooth maps, one can take into account not only the set of coinciding pairs but also the ideal that defines this set. The set of common zeros of such an ideal is the relation of equality of states, and the ideal itself also stores the multiplicities (Appendix~\ref{p03a:multiplicity}).

\begin{definition}[Ideal of equality of states]\label{p03a:d7}
Let $P_{l,i}:\mathbb R^D\to E_{l,\le i}$ be a smooth prefix computation at the boundary $l$ and the first $i$ positions, on the full real space. In the ring $\mathcal B=C^\infty(\mathbb R^D\times\mathbb R^D)$, define the ideal $J_{l,i}$ by the components of the difference $P_{l,i}(x)-P_{l,i}(y)$.
\end{definition}

By Hadamard's lemma, this ideal is also generated by the differences of all smooth scalar functions of $P_{l,i}$. The integral decomposition suffices:
\[
h(u)-h(v)=\sum_j(u_j-v_j)\int_0^1\partial_jh(v+t(u-v))\,dt.
\]
Here the full Euclidean domain is necessary for the global formula; on an arbitrary domain, a local version with corresponding conditions is used.

\begin{theorem}[Double filtration of smooth invariants]\label{p03a:t12}
\begin{enumerate}
\item Under a smooth two-sided causal alignment and a fixed input, the ideal $J_{l,i}$ is preserved.
\item Under a smooth change of input coordinates, it is transferred along the corresponding map of the pair of inputs.
\item The following inclusions hold:
\[
J_{l+1,i}\subseteq J_{l,i},\qquad J_{l,i}\subseteq J_{l,i+1}.
\]
\end{enumerate}
\end{theorem}
\begin{proof}
\textit{Items~1 and~2.} An aligning smooth map expresses the new differences through the old ones by Hadamard's lemma. Applying its inverse gives the reverse inclusion.

\textit{Item~3.} Causality and smooth factorization through the preceding prefix give the first inclusion in depth. A prefix restriction is a coordinate projection, whence the second inclusion.
\end{proof}

Local multiplicities and the intrinsic second derivative refine this invariant; see Appendix~\ref{p03a:multiplicity}.

\subsubsection{Joint regularity of parametric actions}\label{p03a:lift}

A description of pairwise alignments is not sufficient to establish a group of transformations of parameters that depend continuously on the parameters of the model. The following statements formulate exact conditions for such a lift. They do not require a particular way of computing the individual operators. First we establish the conditions for joint continuity of a family of alignments (Proposition~\ref{p03a:p6}), and then the infinitesimal conditions (Remark~\ref{p03a:l7}, Theorem~\ref{p03a:t13}).

\begin{proposition}[Joint continuous lift]\label{p03a:p6}
Let the prefixes $P_l(\theta,x)$ be jointly continuous in $(\theta,x)$ and surjective in $x$, and let their deviation from the identity be bounded locally uniformly in the parameter: on each compact set of parameters, the quantity $\|P_l(\theta,x)-x\|$ is bounded uniformly in $x$. Let a continuous action $T_a$ on the actual parameter space preserve all equality relations of the prefixes and the fixed terminal function. Define the maps $C_l$ by the equality
\[
C_l(a,\theta,P_l(\theta,x))=P_l(T_a\theta,x).
\]
\begin{enumerate}
\item The maps $C_l$ are uniquely defined and jointly continuous.
\item They satisfy the cocycle identity
\[
C_l(ab,\theta)=C_l(a,T_b\theta)\circ C_l(b,\theta).
\]
\end{enumerate}
\end{proposition}
\begin{proof}
\textit{Item~1.} The extended map $(\theta,x)\mapsto(\theta,P_l(\theta,x))$ is a proper surjection: in the preimage of a compact set, the parameters remain in a compact set and $x$ is bounded; the preimage is closed. In the metrizable finite-dimensional case, it and its product with the identity map of the group are quotient maps (this is verified by sequences and boundedness of the preimages). Equality of the fibers gives correctness of the definition, and the quotient property gives joint continuity.

\textit{Item~2.} The cocycle property and invertibility follow from uniqueness.
\end{proof}

For regular prefixes, stronger regularity is obtained by the parametric inverse function theorem; in the singular case a separate verification is necessary.

\paragraph{Infinitesimal conditions}\label{p03a:velocity}

The rate of change of the prefix computation along a vector field on the parameters is given by the formula
\[
V_l(\theta,x)=D_\theta P_l(\theta,x)[v(\theta)],
\]
where
\begin{itemize}
\item $P_l(\theta,x)$~--- the prefix computation, differentiable in $\theta$ for each~$x$;
\item $v(\theta)$~--- a vector field on the declared parameter space, taking into account all links;
\item $T_t$~--- the local flow of the field $v$;
\item $D_\theta P_l(\theta,x)[v(\theta)]$~--- the derivative of the prefix computation with respect to the parameters in the direction $v(\theta)$.
\end{itemize}
The tangent constraints form a family of linear conditions on the velocity of the parameters.

\begin{remark}[Finiteness of the tangent constraints]\label{p03a:l7}
Let $H$ be a finite-dimensional space of parameter velocities (in this remark $H$ does not denote the space of functions on texts), and let $S\subseteq H^*$ be the set of all linear conditions on the velocity obtained on the actual equal fibers and on the terminal boundary. In the linear span of $S$, a basis can be chosen from the elements of $S$ themselves. Therefore there exists a finite subset $S_0\subseteq S$ with $\operatorname{span}S_0=\operatorname{span}S$, and the space of admissible velocities equals the intersection of the kernels of these finitely many conditions.
\end{remark}

The subset $S_0$ is chosen from all the actual constraints; an arbitrary finite sample of probes does not have this property.

In a different setting, finiteness of the number of input probes follows from analyticity of the entire parametric family. In \cite[Theorem~1, Appendix~B]{p03-sarangi2026} it is proved that, for a jointly analytic function on the full real space of inputs and parameters, almost every set of $2q+1$ input probes, where $q$ is the number of real parameters, simultaneously distinguishes all functionally distinct instances. This result is based on the finite-witness theorem of Amir et al.\ \cite[Theorem~A.2, Corollary~A.20]{p03-amir2023}. It concerns equality of the functions themselves, whereas Remark~\ref{p03a:l7} concerns linear constraints on the velocity at a fixed point of the parameters, including constraints on equal fibers. Analyticity on the full real domain is not assumed in the general setting of the chapter.

Finiteness of the system of linear constraints does not ensure integrability. The passage from projectability of a vector field to alignment of its flow is known in the theory of exact aggregation of dynamical systems \cite[Sec.~2.2, Propositions~1--2]{p03-horstmeyer2016}. There, a smooth surjective submersion and a smooth field are considered. In our case, prefixes depending on parameters and an induced field with an explicitly given uniqueness condition are considered, including for singular fibers. For an invertible interblock alignment, the conditions of the full domain, of surjectivity of the prefixes, of a common two-sided interval of the flow, and the corresponding topological conditions stated in the preceding statements and in Appendix~\ref{p03a:analytic} are preserved. In addition, fixedness of the terminal function is required.

\begin{theorem}[Condition of actual integration]\label{p03a:t13}
\begin{enumerate}
\item A necessary condition for a differentiable lift of the flow is the factorization $V_l(\theta,x)=u_l(\theta,P_l(\theta,x))$ at each boundary and the equality $V_L=0$ on the fixed terminal boundary.
\item The factorization is equivalent to constancy of $V_l$ on each fiber of the prefix.
\item If the prefixes are surjective in $x$, the factorization holds on the whole domain of the flow, and $V_L=0$, and the induced field $u_l$ is continuous and locally Lipschitz in the state, locally uniformly in the parameter, then the flow lifts to actual invertible interblock alignments on the corresponding intervals.
\end{enumerate}
\end{theorem}
\begin{proof}
\textit{Item~1}~--- differentiation of the lifting equation in $t$ at zero.

\textit{Item~2.} A function of $x$ factors through $P_l(\theta,\cdot)$ if and only if it is constant on the fibers of this map.

\textit{Item~3.} The trajectory $z(t)=P_l(T_t\theta,x)$ solves the equation
\[
z'=u_l(T_t\theta,z).
\]
Uniqueness of solutions in both directions ensures preservation and reflection of equality of fibers. Surjectivity gives the construction of invertible maps; Theorem~\ref{p03a:t10} and Proposition~\ref{p03a:p6} give the required alignments under their topological conditions. The equality $V_L=0$ ensures preservation of the terminal map.
\end{proof}

For a fixed point of the parameters, the space of necessary velocities $K_\theta$ is the intersection of the kernels of the linear functionals defined by the differences of derivatives on equal fibers and by the terminal derivative. If the dimension of the parameter space is $p$, at most $p$ independent rows can be chosen from all these rows. On a regular domain with local smooth sections, the induced field is smooth; on singular fibers, additional conditions are needed.

Additional analytic criteria of integration, the local classification of parameters, and canonical representatives are considered in Appendix~\ref{p03a:analytic}.

\subsection{Quotient spaces and nontriviality}\label{p03a:a6}
The constructed invariants make it possible to pose precisely the question of distinctions that are preserved by the intermediate computation but are not reflected in the external observation. For this purpose, quotient spaces are introduced (Definition~\ref{p03a:d6}). Then their completeness and a criterion for their nontriviality are established (Theorem~\ref{p03a:t3}), together with a way to compute them from the tables of states (Proposition~\ref{p03a:p11}) and a condition for the realization of a corresponding example (Section~\ref{p03a:collision}).

In contrast to the minimal predictive statistic \cite{p03-shalizi2001} and to unobservable changes of attention weights \cite{p03-brunner2020}, here an external observation on a common family of texts is fixed and spaces of functions on this family are compared. A general criterion for identifiability of a property of a representation from the external function, based on its constancy on classes of equivalent predictors, is formulated in \cite[Theorem~3.3, Corollary~3.3.1]{p03-sevetlidis2026}. Below a more concrete object is considered: two relative vector spaces of functions on fixed input labels, their completeness, and their dimensions.

The external observation identifies some texts. The distinctions that the state on the boundary preserves inside such classes are not visible from outside; the quotient spaces measure them.

\begin{definition}[Quotient spaces]\label{p03a:d6}
Let $Y_i:\Omega\to Y$ be a fixed external observation that factors through the complete live boundary $X_i$: the value of $Y_i$ on a text is determined by the state $X_i$ on it. Denote by $B_i=A(Y_i)$ the algebra of functions that are constant on the equality classes of $Y_i$. From the factorization it follows that $B_i\subseteq A_i$.

Define two subspaces of the common vector quotient $H/B_i$:
\begin{align*}
\mathcal D_i&=A_i/B_i &&\text{--- full remainder},\\
\mathcal E_i&=(M_i+B_i)/B_i &&\text{--- affinely accessible remainder}.
\end{align*}
Here:
\begin{itemize}
\item $\mathcal D_i$~--- all distinctions preserved inside, up to the external observation; this space is called the \emph{full remainder};
\item $\mathcal E_i$~--- their affinely accessible part; this space is called the \emph{affinely accessible remainder}.
\end{itemize}
These objects are vector quotients and not quotient algebras: $B_i$ need not be an ideal of $A_i$.
\end{definition}

\begin{theorem}[Completeness and nontriviality of the quotient spaces]\label{p03a:t3}
Let the external observation $Y_i$ be one and the same, and let the labels be fixed.
\begin{enumerate}
\item The space $\mathcal D_i$ is a complete relative invariant of bijective comparison of reached states.
\item The space $\mathcal E_i$ is invariant under affine comparison but is not necessarily complete by itself.
\item The dimension of the full remainder equals
\[
\dim\mathcal D_i=|X_i(\Omega)|-|Y_i(\Omega)|.
\]
\item The dimension of the affinely accessible remainder equals
\[
\dim\mathcal E_i=\dim M_i-\dim(M_i\cap B_i).
\]
\item The following three conditions are equivalent:
\begin{enumerate}
\item $\mathcal E_i\ne0$;
\item $\mathcal D_i\ne0$;
\item there exist $\omega,\omega'\in\Omega$ such that $Y_i(\omega)=Y_i(\omega')$ but $X_i(\omega)\ne X_i(\omega')$.
\end{enumerate}
\end{enumerate}
For a fixed positional partition, the whole system over $i$ is considered; additional actual readers must be included in the marking (Definition~\ref{p03a:d4}).
\end{theorem}
\begin{proof}
\textit{Item~1.} From the image $\mathcal D_i$ one recovers $A_i$ as the full preimage under the quotient map $H\to H/B_i$. Completeness follows from Lemma~\ref{p03a:t2}.

\textit{Item~2.} Invariance of $\mathcal E_i$ follows from the invariance of $M_i$.

\textit{Items~3 and~4.} The dimension formulas are obtained from Lemma~\ref{p03a:l1} and the rank-nullity theorem.

\textit{Item~5.} The space $\mathcal E_i$ is zero if and only if $M_i\subseteq B_i$. The latter means that each coordinate of $X_i$ is constant on each class of $Y_i$, that is, equality of $Y_i$ implies equality of $X_i$. Hence $A_i\subseteq B_i$, and, taking the reverse inclusion into account, $A_i=B_i$ and $\mathcal D_i=0$. The reverse implications are immediate.
\end{proof}

The equivalence of item~5 gives a concrete result: if the external observation identifies two texts that are distinguishable inside, then there exists an affine reading that detects the difference. It is not claimed that such a reading is one of the standard operators.

The remainder is computed from the tables of states without choosing an internal basis.

\begin{proposition}[Contrast operator]\label{p03a:p11}
Choose a reference text in each equality class of $Y_i$ and denote by $o(\omega)$ the support of the class of the text $\omega$. Define the \emph{contrast operator} $\Delta_Y:H\to H$ by the formula
\[
(\Delta_Yf)(\omega)=f(\omega)-f(o(\omega)).
\]
\begin{enumerate}
\item The kernel of the operator equals $\ker\Delta_Y=B_i$.
\item The full remainder is isomorphic to the image of the algebra of distinctions: $\mathcal D_i\cong\Delta_Y(A_i)$.
\item The affinely accessible remainder is isomorphic to the image of the affine readings: $\mathcal E_i\cong\Delta_Y(M_i)=\Delta_Y(L_i)$.
\item The dimension $\dim\mathcal E_i$ equals the rank of the \emph{contrast matrix} with columns $X_i(\omega)-X_i(o(\omega))$, $\omega\in\Omega$.
\end{enumerate}
\end{proposition}
\begin{proof}
\textit{Item~1.} The equality $\Delta_Yf=0$ means that $f$ coincides with its value at the support throughout the class, that is, it is constant on the classes of $Y_i$; hence $\ker\Delta_Y=B_i$.

\textit{Items~2 and~3.} Consequently, $\Delta_Y$ induces an embedding $H/B_i\to H$ that carries $\mathcal D_i$ and $\mathcal E_i$ to $\Delta_Y(A_i)$ and $\Delta_Y(M_i+B_i)=\Delta_Y(M_i)$. The constants lie in $B_i$, hence $\Delta_Y(M_i)=\Delta_Y(L_i)$.

\textit{Item~4.} For a coordinate reading $f=\lambda\circ X_i$ we have $(\Delta_Yf)(\omega)=\lambda\bigl(X_i(\omega)-X_i(o(\omega))\bigr)$, and the dimension of the image of $L_i$ equals the rank of the contrast matrix.
\end{proof}

\begin{corollary}[Limit of a broad bijective comparison]\label{p03a:c1}
Let $X$ and $X'$ be two compared representations of one set of labeled texts (Definition~\ref{p03a:d2}). Let, under prefix consistency of the input map and of the steps (Definition~\ref{ltint:p00:prefix}), both representations be injective on the set of admissible prefixes, that is, texts with different first $i$ symbols have different states $X_i$ and different states $X'_i$.
\begin{enumerate}
\item Their relations $K_i$ coincide with the relation of equality of prefixes.
\item For coinciding external observations and corresponding readings, a broad bijective comparison of reached states does not separate such representations. The remainder may be nonzero but identical.
\item If for each~$i$ the affine hull~$M_i$ of each representation also coincides with the entire space of functions of the corresponding prefixes, the discriminating power of the full affine invariant also degenerates.
\end{enumerate}
Neither injectivity nor coincidence of the affine hull with the entire space of functions is assumed for an arbitrary transformer.
\end{corollary}
\begin{proof}
\textit{Item~1.} The state on the boundary is obtained from the input symbols by a composition of prefix consistent steps. By Items~6 and~2 of Proposition~\ref{ltint:p00:f02}, the composition preserves prefix consistency, and prefix consistency implies full prefix causality. Therefore $X_i(\omega)$ depends only on the first $i$ symbols of the text~$\omega$, and texts with equal prefixes of length~$i$ have equal states. Conversely, by injectivity only texts with equal prefixes have equal states. Consequently, $(\omega,\omega')\in K_i$ if and only if the prefixes of length~$i$ of the texts $\omega$ and~$\omega'$ are equal. The same argument holds for $X'_i$, hence $K_i=K'_i$ for all~$i$.

\textit{Item~2.} By Item~1 and Lemma~\ref{p03a:t2} there is a family of bijections $C_i$, consistent with the prefix restrictions, for which $C_i(X_i(\omega))=X'_i(\omega)$, and moreover $A_i=A'_i$. The corresponding readings $r$ and~$r'$ define one function on the texts, that is, $r'\circ X'_i=r\circ X_i$. By Lemma~\ref{p03a:l2} the map $C_i$ aligns these readings as well. Therefore a bijective comparison of the reached states does not separate the representations. The external observation $Y_i$ is common to them, hence $B_i=B'_i$ and $\mathcal D_i=A_i/B_i=\mathcal D'_i$. By Item~3 of Theorem~\ref{p03a:t3} the dimension of this remainder equals the number of different prefixes of length~$i$ in~$\Omega$ minus $|Y_i(\Omega)|$. It is positive if the external observation identifies two texts with different prefixes of length~$i$.

\textit{Item~3.} By Item~1 the space of all functions of the prefix of length~$i$ equals~$A_i$. If the affine hulls of both representations coincide with this space, then $M_i=A_i=A'_i=M'_i$ for all~$i$. By Item~2 of Theorem~\ref{p03a:t1} one invertible causal affine map aligns the representations, hence the full affine invariant $(M_i)_{i=1}^n$ does not separate them.
\end{proof}

The degeneration of linearly invariant comparisons under full row rank is known \cite[Theorem~1]{p03-kornblith2019}. Conditions for typical injectivity of discrete inputs under analytic architectural and parametric assumptions are considered in \cite[Theorems~2.2--2.3]{p03-nikolaou2026} and \cite[Theorem~2.7]{p03-strauss2025}. The result \cite[Theorem~1]{p03-sutter2025} is also related to the limitations of broad nonlinear comparisons. Here injectivity is a condition of the corollary and not a property of an arbitrary instance. The following example shows the possibility of differing intermediate fibers in a special admissible profile.

\subsubsection{Existence of a nontrivial remainder}\label{p03a:collision}

We show the conditional existence of two transformers of one profile that have the same external function and different invariant structures of the intermediate boundary. The example is built on a \emph{collision}~--- a coincidence of the results of an operator on two distinct arguments. In accordance with Definition~\ref{p03a:d1}, the collision must refer to the entire live state: if a separate preserved argument of the continuation distinguishes two inputs, a collision of one component of the hidden state is not a collision of the complete boundary. In the realization given below, such a workaround is absent.

External nonidentifiability of internal representations is known for various classes of neural networks \cite{p03-godfrey2022,p03-vlacic2021,p03-roeder2021}; a general sufficient cause of nonidentifiability is the addition of a feature that is not used by the predictor \cite[Proposition~3.4, Theorem~3.5]{p03-sevetlidis2026}. Comparison of the representations of optimal models with an admissible alignment error requires a smooth invertible decoder and convexity of the support of the representations \cite[Theorem~1, Appendix~A.3.2]{p03-nelson2026}. For a LLaMA-like decoder under nondegeneracy conditions, the parameters are identified from the external function up to an explicitly given group \cite[Theorem~4.1]{p03-konda2026}, and the functions of the sublayers under weaker conditions \cite[Definition~4.6, Theorem~4.7(i)]{p03-konda2026}. These results do not exclude degenerate profiles, and in Appendix~D.4 of the same work a permutation of an identity block and a neighboring block gives equal external functions with a different arrangement of sublayers. The divergence of the output distributions under permutation and replacement of layers is measured experimentally in \cite[Sec.~3.1, 4]{p03-garcia2026}. In the example given below, the width and the types of states do not change, the external function coincides exactly on the common domain of the composition, and the irreversible collision excludes even a bijective alignment of the intermediate states and allows us to compute the quotient spaces.

\begin{theorem}[Irreversible local collision and equality of the external function]\label{p03a:t4}
Let one fixed profile admit, in two consecutive steps of one type, the identity operator $I$ and a position-wise operator $F:E\to E$. Suppose that there are three affinely independent states $a,b,c\in E$ satisfying
\[
F(a)=F(b)=a,\qquad F(c)=c.
\]
Let the complete boundary after the first step not contain a separate copy of the original state, and let the fixed external reading distinguish $a$ and $c$.
\begin{enumerate}
\item The sequences of steps $(F,I)$ and $(I,F)$ have one external function on the common domain of the composition (Lemma~\ref{ltint:p00:composition}).
\item Their intermediate states on texts with $a,b$ are not aligned by an invertible recoding.
\end{enumerate}
\end{theorem}
\begin{proof}
\textit{Item~1.} Both compositions equal $F$.

\textit{Item~2.} In the first model, the inputs $a$ and $b$ lead to one intermediate state, and in the second~--- to different ones. An invertible map cannot align these two tables, since it must preserve equality of states.
\end{proof}

One sufficient operator condition for the existence of such an $F$ is the presence of a scalar channel $\psi:E\to\mathbb R$ and a free linear output map with a parameter $u\in E$, defining the family
\[
F_u(x)=x+\psi(x)u.
\]
If $\psi(a)=\psi(c)=0$, $\psi(b)\ne0$, and the values $u=0$ and $u=(a-b)/\psi(b)$ are admissible, substitution gives, respectively, the identity operator and the required collision. For membership in a differentiability class, the corresponding regularity and admissibility of the domains must be verified. The way the scalar channel is computed is not used in the proof.

For the texts $\Omega=\{a,b,c\}^n$ under a position-wise action, prefix consistency, and an external observation that includes all positional readings, or the readings of all first $i$ prefixes, that distinguish the two possible states at each position, model A with the first step $F$ and model B with the first step $I$ have the quantities given in Table~\ref{pci:tab:collision}.

\begin{center}\small
\captionof{table}{Analytic comparison of two models with the same external function: A performs $(F,I)$, B --- $(I,F)$, where $I$ is the identity, $F(a)=F(b)=a$, $F(c)=c$. For a prefix of length $i$ over $\{a,b,c\}$ with a positional reading that distinguishes $a$ and $c$, the table gives the number of internal states and the dimensions of the affine hull $M_i$, of the full remainder $\mathcal D_i$, and of the affinely accessible remainder $\mathcal E_i$.}\label{pci:tab:collision}
\begin{tabular}{p{0.54\linewidth}p{0.17\linewidth}p{0.17\linewidth}}\hline
\textbf{Quantity} & \textbf{Model A} & \textbf{Model B} \\ \hline
Number of internal states of the prefix & $2^i$ & $3^i$ \\
$\dim M_i$ & $1+i$ & $1+2i$ \\
$\dim\mathcal D_i$ & $0$ & $3^i-2^i$ \\
$\dim\mathcal E_i$ & $0$ & $i$ \\
\hline\end{tabular}\end{center}

Indeed, the external result distinguishes only the positions occupied by $c$. In the first model, the affine hull is generated by the constant and the indicators of $c$ at the positions; in the second, the indicators of $b$ are added. Affine independence of $a,b,c$ guarantees the existence of these affine functions. Their linear independence follows from substituting the text consisting only of $a$ and the texts with single replacements. For model B, an affine function belongs to the algebra of functions of the external observation if and only if the coefficients of all indicators of $b$ equal zero: this is verified by replacing $a$ by $b$ at one position while the external observation is unchanged. Therefore the formulas are obtained from Theorem~\ref{p03a:t3}. If the external observation contains only the last reading, these numerical formulas do not carry over automatically.

The table shows that the affinely accessible part of the remainder can be an arbitrarily small fraction of the full remainder.

\begin{corollary}[Linear-exponential gap]\label{p03a:c3}
\begin{enumerate}
\item For every representation,
\[
\dim\mathcal E_i\le\sum_{j\le i}\dim E_{\ell,j}.
\]
\item The dimension $\dim\mathcal D_i$ may grow exponentially in $i$: in model B,
\[
\frac{\dim\mathcal E_i}{\dim\mathcal D_i}=\frac{i}{3^i-2^i}\to0.
\]
\end{enumerate}
\end{corollary}
\begin{proof}
\textit{Item~1.} By Proposition~\ref{p03a:p11}, the dimension of $\mathcal E_i$ equals the rank of the contrast matrix whose rows correspond to the coordinates of the first $i$ positions; hence the estimate.

\textit{Item~2.} The ratio for model B is taken from Table~\ref{pci:tab:collision}.
\end{proof}

Consequently, affine readings detect at most a number of independent directions of the remainder that is linear in the length, while the full remainder may grow exponentially, and the gap is realized already with three states of a position.

Appendix~\ref{p03a:realization} gives a concrete realization of the stated conditions. The example establishes the possibility of a distinguishable structure beyond the external result, but not its presence in every instance and not its semantic nature.

\subsection{Classifiability of the intermediate structure}\label{p03a:a7}
The preceding sections give complete invariants of individual boundaries and individual actions. Now the entire intermediate structure of an instance is considered at once: the states of all residual boundaries together with the readers, writers, and internal vertices. First we define the elementary residual diagram (Definition~\ref{p03a:d8}), its linear recodings (Definition~\ref{p03a:recode}), and the contracts of normalization (Definition~\ref{p03a:stab}). Then the central theorem of the chapter is formulated (Theorem~\ref{p03a:t14}), after which its contracts are verified for modern decoders.

An elementary residual diagram is a special case of the elementary diagram of Definition~\ref{p03a:dgr}. It fixes only those properties of the operators that the proof uses: addition in the residual connection, normalization, commutation of the internal operations with the gauges of the vertices, and the fixed coordinates of the marked data.

The general contract for the composition of components of the computation and shared parameters is given by Definition~\ref{ltint:p00:f05}. For residual connections we use Proposition~\ref{ltint:p00:src:a08:prop:residual}, and for normalizations~--- the relations from Propositions~\ref{ltint:p00:src:a08:prop:rms} and~\ref{ltint:p00:src:a08:prop:ln}. Below these conditions are refined for the complete classification of a marked diagram.

\begin{definition}[Elementary residual diagram]\label{p03a:d8}
An \emph{elementary residual diagram} of depth $L$ and width $d$ consists of the following data, common to all positions.
\begin{enumerate}
\item \emph{Residual boundaries} $\ell=0,\ldots,L$ with position states in $E=\mathbb R^d$ and addition arrows $E\times E\to E$, $(x_\ell,u_\ell)\mapsto x_{\ell+1}=x_\ell+u_\ell$, where the block output $u_\ell\in E$ is the sum of the outputs of its writers.
\item \emph{Normalization nodes} $\nu:E\to E$ at the inputs of blocks and before the output reading.
\item \emph{Transport vertices} $k$: a reader $R_k:E\to F_k$ of the normalized state, a writer $W_k:F_k\to E$, and operations between them that commute with all linear maps of the space $F_k$; such is aggregation over positions with scalar weights.
\item \emph{Pair vertices} $k$: readers $P_k,Q_k:E\to F_k$ of the normalized state, entering the subsequent computation only through the values $\langle P_kx,Q_ky\rangle$.
\item \emph{Marked data}: vectors $v_a\in E$ with fixed labels~--- token embedding vectors and writer biases, as well as covectors with fixed output coordinates (rows of the output reading, gate covectors), written as vectors of the space $E$.
\item \emph{Scalar tables}: numerical parameters on which recodings do not act,~--- masks, frequencies of the positional encoding, parameters of the nonlinearities inside the vertices.
\end{enumerate}
\end{definition}

A recoding of a diagram changes the coordinates in all its spaces at once: on the residual boundaries, on the outputs of writers and normalizations, and in the spaces of the internal vertices.

\begin{definition}[Linear recoding of an elementary residual diagram]\label{p03a:recode}
A \emph{linear recoding} is given by invertible affine maps of the residual boundaries, invertible linear maps of the writer outputs and of the normalization outputs, \emph{gauges} $C_k\in GL(F_k)$ of the transport and pair vertices, and a permutation $\sigma$ from a finite group $\mathfrak S$ of permutations of vertices of the same type within the blocks. All maps are the same at all positions. A recoding \emph{aligns} the diagrams $\mathcal G$ and $\mathcal G'$ if, after the permutation $\sigma$, each arrow of $\mathcal G'$ is obtained from the corresponding arrow of $\mathcal G$ by conjugation with the maps of its source and target, where on the $Q_k$ side of a pair vertex the gauge acts contragrediently, $Q_k\mapsto C_k^{-\top}Q_k$; marked data go to marked data, and the scalar tables coincide.
\end{definition}

Normalization restricts the admissible maps of the residual stream: a map applied before the normalization must give the same result as a map applied after it. The group of such maps and two conditions on the normalization are given by the following definition.

\begin{definition}[Stabilizer of the normalization and its contracts]\label{p03a:stab}
The \emph{stabilizer of the normalization} is the group
\[
\operatorname{St}(\nu)=\{A\in GL(d):\ \nu\circ A=A\circ\nu\}.
\]
The normalization satisfies the \emph{contracts}
\begin{align*}
&\text{(N1)}\quad\nu^{-1}(0)=\{0\} &&\text{--- it vanishes only at zero};\\
&\text{(N2)}\quad\nu\circ A=B\circ\nu,\ A,B\in GL(d)\ \Longrightarrow\ B=A &&\text{--- the maps on both sides coincide}.
\end{align*}
\end{definition}

\begin{remark}
The affine class on the residual boundaries does not narrow the continuous alignments: by Proposition~\ref{p03a:p5}, continuous invertible maps that align addition of independent arguments are affine and have a common linear part. Positional uniformity reflects the commonness of parameters across positions: a recoding that is realized by a change of the parameters of the instance acts identically at all positions. Position-dependent actions are considered in Sections~\ref{p03a:positions} and~\ref{p03a:joint}. The biases of the readers of internal vertices are accounted for by the extension $E\oplus\mathbb R$ with the map $A\oplus1$ and a marked vector of the additional coordinate.
\end{remark}

In an attention block, the value map, the scalar averaging, and the output projection of a head form a transport vertex. The query and the key form a pair vertex, since their interaction is given by a scalar score. The mask and the parameters of the positional transformation are fixed in the scalar tables. If positional rotations stand between the reading and the scalar score, the admissible gauges must preserve these scores as well at all permitted positions.

The symbol $\operatorname{pr}_S$ denotes the orthogonal projector onto a subspace $S$.

\begin{theorem}[Classifiability of the intermediate structure]\label{p03a:t14}
Let $\mathcal G$ and $\mathcal G'$ be elementary residual diagrams of one scheme, let the normalization $\nu$ satisfy the contracts (N1) and (N2) of Definition~\ref{p03a:stab}, and let the scheme contain at least one normalization node.
\begin{enumerate}
\item \emph{Rigidity.} Every recoding that aligns $\mathcal G$ with $\mathcal G'$ acts on all residual boundaries, on the outputs of all writers, and on the outputs of all normalizations by one linear map $A$, and $A\in\operatorname{St}(\nu)$. Conversely, every $A\in\operatorname{St}(\nu)$ extends to a recoding of the diagram $\mathcal G$.
\item \emph{Compact stabilizer.} If the group $\operatorname{St}(\nu)$ is compact, the classes of diagrams are separated by the values of invariant polynomials on the family
\[
\mathcal F(\mathcal G)=\bigl(W_kR_k,\ P_k^{\top}Q_k,\ \operatorname{pr}_{\ker R_k},\ \operatorname{pr}_{\operatorname{im}W_k},\ \operatorname{pr}_{\ker P_k},\ \operatorname{pr}_{\ker Q_k},\ v_av_b^{\top}\bigr)_{k,a,b}
\]
and on the vectors $v_a$ together with the scalar tables, up to $\sigma\in\mathfrak S$; the transposition and the orthogonal projectors are taken with respect to a scalar product invariant under $\operatorname{St}(\nu)$. If $\operatorname{St}(\nu)=O(d)$, the diagrams are aligned if and only if, for some $\sigma\in\mathfrak S$, the scalar tables of $\mathcal G$ and $\sigma\mathcal G'$ coincide and the traces of all corresponding words of length at most $L(d)$ (Section~\ref{p03a:joint}) in the families $\mathcal F(\mathcal G)$, $\mathcal F(\sigma\mathcal G')$ and their transposes coincide.
\item \emph{Full linear group.} Let $\operatorname{St}(\nu)=GL(d)$, $m\le d$, and let the scheme contain transport vertices $k_1,k_2$ in different blocks with $\dim F_{k_1},\dim F_{k_2}\ge m$. Then pairs $(X,Y)$ of real matrices of order $m$ embed into the diagrams of this scheme so that two diagrams are aligned if and only if the corresponding pairs are simultaneously similar. For $m\ge2$, there is no continuous complete invariant with values in a Hausdorff space on the space of diagrams.
\end{enumerate}
\end{theorem}

The theorem separates the contributions of two nodes. The residual connection forces one map on all boundaries; this follows from Proposition~\ref{p03a:p5} and does not depend on the design of the blocks. The normalization determines which group this map belongs to; the case $\operatorname{St}(\nu)=GL(d)$ corresponds to the identity normalization $\nu=\mathrm{id}$, that is, to a scheme without normalization. After the gauge is fixed, the internal vertices leave on the residual stream only their compositions, kernels, and images; this is a consequence of the marked flag invariant of Theorem~\ref{p03a:t8}. The problem of simultaneous similarity of a pair of matrices is the canonical wild problem: the classification of representations of every finite-dimensional algebra reduces to it \cite{p03-gelfand1969,p03-belitskii2003}. The proof of the theorem is given in Appendix~\ref{p03a:centralproof}.

For LLaMA-type decoders, Konda \cite[Sec.~3.4, Theorem~4.1, Corollary~4.2]{p03-konda2026} studies identifiability of the effective parameters from the external function on real inputs under general position conditions, including a condition on the frequencies of the rotary encoding. The compensating transformations described in that work correspond to transformations of individual vertices of the diagram considered below under the same restrictions on the profile. Theorem~\ref{p03a:t14} answers a different question: it classifies the alignment of elementary diagrams under the declared contracts, including degenerate data. It does not claim that equality of external functions is always sufficient for alignment of diagrams. For a special one-layer attention model with several heads and a scalar output, Kim and Kim \cite[Theorems~5.1--5.2]{g10-kim2026} obtain a stronger inverse-problem result: given access to real inputs, a canonical family of effective heads is determined. This setting does not cover an arbitrary residual diagram with a finite catalog of texts.

The contracts of the theorem hold for RMS normalization with a positive regularization constant.

\begin{proposition}[Stabilizer of RMS normalization]\label{p03a:p13}
Let $\varepsilon>0$ and
\[
N_\varepsilon(x)=\frac{x}{\sqrt{\|x\|^2/d+\varepsilon}}.
\]
If $N_\varepsilon\circ A=B\circ N_\varepsilon$ for $A,B\in GL(d)$, then $B=A\in O(d)$. Consequently, $N_\varepsilon$ satisfies the contracts (N1), (N2) and $\operatorname{St}(N_\varepsilon)=O(d)$.
\end{proposition}
\begin{proof}
For $x\ne0$ and real $t$, substitute $tx$:
\[
\frac{tAx}{\sqrt{t^2\|Ax\|^2/d+\varepsilon}}=\frac{tBx}{\sqrt{t^2\|x\|^2/d+\varepsilon}}.
\]
Therefore $Ax=\lambda Bx$ with $\lambda=\|Ax\|/\|Bx\|>0$, independent of $t$, and
\[
t^2\|Ax\|^2/d+\varepsilon=\lambda^2\bigl(t^2\|x\|^2/d+\varepsilon\bigr)\quad\text{for all }t.
\]
Comparing the constant terms gives $\lambda=1$, and here $\varepsilon>0$ is essential; comparing the coefficients of $t^2$ gives $\|Ax\|=\|x\|$. Therefore $Bx=Ax$ and $A$ preserves the norm. The contract (N1) is evident, and the inclusion $O(d)\subseteq\operatorname{St}(N_\varepsilon)$ follows from the preservation of the norm by an orthogonal map.
\end{proof}

\begin{remark}
The inclusion $O(d)\subseteq\operatorname{St}(N_\varepsilon)$ is used in SliceGPT \cite[Theorem~1]{p03-ashkboos2024}, and an orthogonal map of the residual stream and, for $\varepsilon=0$, a positive scale belong to the symmetry group of LLaMA-type decoders \cite[Sec.~3.4, Theorem~4.7]{p03-konda2026}; the equality $\operatorname{St}(N_\varepsilon)=O(d)$ and the contract (N2) are proved above. In the author version of the work of Wang and Wang \cite[Lemma~27]{p03-wang2026gauge}, a different setting is considered: the same map on both sides of a fixed affine LayerNorm. This result is not used in the proof of our statement about RMS normalization; maximality of the groups for arbitrary profiles does not follow from it. The scale vector of the normalization is transferred to the readers that follow it.

For $\varepsilon=0$, the pairs $(A,B)$ with $N_0\circ A=B\circ N_0$ on nonzero vectors have the form $(sO,O)$, where $s>0$ and $O\in O(d)$. Therefore the diagonal stabilizer $\operatorname{St}(N_0)$, by the adopted definition, is still equal to $O(d)$, whereas the projection of the set of two-sided alignments onto the input map equals the noncompact group $\mathbb R_{>0}\cdot O(d)$. The contract (N2) is violated, and this case is not covered by the theorem. LayerNorm violates the contract (N1): it vanishes on the line of constant vectors. Networks with LayerNorm reduce to RMS normalization by moving the centering into the preceding writers \cite{p03-ashkboos2024}.
\end{remark}

\begin{remark}[Vertices of modern decoders]
\label{p03a:modern-vertices}
The values and the output matrix of an attention head form a transport vertex with the gauge $GL(d_v)$, since the attention weights are scalar over channels. Queries and keys without rotary encoding form a pair vertex with the gauge $GL(d_k)$. The heads of a block are permuted by the group $\mathfrak S$. For shared keys and values in a group of $H$ heads, the gauge is one per group \cite[Sec.~3.4]{p03-konda2026}: the vertex has one common map and $H$ maps of heads, and by Theorem~\ref{p03a:t8} applied to the joint map of the heads, the family $\mathcal F$ includes the compositions of all pairs and the blocks of orthogonal projectors onto the images of the joint maps in $E^H$. Neuron $k$ of a gated layer computes $w_k\,\phi(g_k^{\top}\nu(x))\,u_k^{\top}\nu(x)$; this is a one-dimensional transport vertex $(u_k^{\top},w_k)$ with the gauge $GL(1)$, the gate covector $g_k$ is marked, and the neurons of a block are permuted by the group $\mathfrak S$. The form of the gate function $\phi$ is not used.

A plane $p$ of rotary positional encoding rotates the query and the key by an angle proportional to the position. If all complex eigenvalues $e^{i\omega_p}$ and $e^{-i\omega_p}$ of the unit discrete rotation are pairwise distinct, the gauges commuting with all such rotations act in each plane by a complex scalar $c_p\in GL(1,\mathbb C)$ \cite[Condition~F, Sec.~3.4]{p03-konda2026}. Distinctness of the real frequencies $\omega_p$ alone is not sufficient: for discrete positions, their values modulo $2\pi$ are essential. For repeated eigenvalues, the joint action on the corresponding subspaces must be preserved. Therefore each plane is a complex one-dimensional pair vertex with readers $P_p,Q_p:E\to\mathbb C$ and the action $(P_p,Q_p)\mapsto(c_pP_p,\bar c_p^{-1}Q_p)$. The form
\[
S_p(x,y)=P_p(x)\overline{Q_p(y)}
\]
is invariant under gauges, and for $S_p\ne0$ it determines the pair $(P_p,Q_p)$ up to a gauge: $P_p(x)=S_p(x,y_0)/\overline{Q_p(y_0)}$ for any $y_0$ with $Q_p(y_0)\ne0$. Therefore, in the general case $S_p\ne0$, the composition $P_k^{\top}Q_k$ in the family $\mathcal F$ is replaced by the pair of real bilinear forms $\operatorname{Re}S_p$, $\operatorname{Im}S_p$; planes with $S_p=0$ require separate treatment.
\end{remark}

The theorem changes the choice of equivalence when representations are compared. Similarity measures that are invariant under all invertible linear maps, for example canonical correlation analysis, identify representations that the physically admissible group distinguishes: for RMS normalization with $\varepsilon>0$, the alignments of the residual stream are orthogonal, and the lengths and angles of the residual vectors are invariants of the computation, whereas the isotropic scale is not a symmetry. For the full linear group, the classification of the entire diagram, moreover, becomes wild. Therefore, for models with RMS normalization, orthogonal equivalence is the natural one, and a complete invariant of the entire structure is given by the second item of the theorem. This conclusion agrees with the argument of Kornblith et al.\ against similarity measures invariant under all invertible linear maps \cite{p03-kornblith2019}, but it is obtained from the design of the computation and not from the properties of the estimate.

\subsection{The system of invariants and the limits of applicability}\label{p03a:catalog}

The results form several consistent but not interchangeable levels. Table~\ref{pci:tab:invariant-families} lists them: for each family, it gives the object and the action, the preserved structure, and the place where the criterion is established.

\begingroup\small\begin{longtable}{>{\raggedright\arraybackslash}p{0.31\linewidth}>{\raggedright\arraybackslash}p{0.37\linewidth}>{\raggedright\arraybackslash}p{0.22\linewidth}}
\caption{Twelve families of invariant structures: the compared objects, the admissible transformations, the mathematical structures preserved, and references to the established criteria. Completeness refers only to the declared action and not to arbitrary changes of parameters.}\label{pci:tab:invariant-families}\\\hline
\textbf{Object and action} & \textbf{Mathematical structure preserved by the action} & \textbf{Where established} \\ \hline
\endfirsthead
\hline
\textbf{Object and action} & \textbf{Mathematical structure preserved by the action} & \textbf{Where established} \\ \hline
\endhead
\hline
\endfoot
General linear, orthogonal, conformal, discrete, and affine maps of channels & Kernels, Gram matrix, normalized Gram matrix, discrete classes of rows, differences & Sec.~\ref{p03a:channel} \\
Scalar mixing of positions & Flag of vector-valued hulls & Sec.~\ref{p03a:positions} \\
Full block causal mixing & Functional flags; when readers are added --- preimages, images, and the composition & Secs.~\ref{p03a:a2}, \ref{p03a:a3} \\
Joint channel-positional action & Joint transporter or traces of words in blocks of projectors & Sec.~\ref{p03a:joint} \\
The entire sequence and transfer of a causal flag & Full Gram matrix and Gram matrices of the graded pieces, or the corresponding linear transporters & Sec.~\ref{p03a:positions} \\
Independent and linked interlayer actions & Typed arrows, shared parameters, joint markings; relative modules & Secs.~\ref{p03a:a4}, App.~\ref{p03a:diagram} \\
Local centerings and linked shifts & Fiber decomposition, joint image of shifts, and the conditions for its saturation & Sec.~\ref{p03a:saturation}, App.~\ref{p03a:shifts} \\
Nonlinear compensation & Equality of reached fibers, support-dependent quotients, necessity of the reader & Secs.~\ref{p03a:a2}, \ref{p03a:shear}, \ref{p03a:reader} \\
Internal readers, score and positional operators & Joint diagrams, covariance conditions, and exact stabilizers & App.~\ref{p03a:diagram}, \ref{p03a:jointapp} \\
Linked parameters, fixed features, degenerate ranks & Common space of constraints, criteria of coefficient realizability & Sec.~\ref{p03a:parameters} \\
Infinitesimal and finite alignments & Fiber factorization of velocities, integration, local analytic ideals & Sec.~\ref{p03a:lift}, App.~\ref{p03a:analytic} \\
Topology, regularity, external equivalence & Fibers, algebras of readings, local multiplicities, limits of continuous completeness & Sec.~\ref{p03a:a5}, App.~\ref{p03a:canonical} \\
\hline\end{longtable}\endgroup

The twelve families listed cover the considered ways of changing representations and their markings. Theorem~\ref{p03a:t14} connects them for the entire diagram of an instance: residual connections and normalization leave one map of the residual stream, and for an orthogonal stabilizer the families reduce to one complete invariant. Completeness for a declared action does not prove a physical lift to admissible parameters. Equality of the invariant of a supergroup does not mean membership in one orbit of a narrower group. Local operators may impose additional restrictions on stabilizers and alignments; these cannot be transferred between architectures without verification. Theorem~\ref{p03a:t14} establishes the maximal group of linear recodings of an elementary diagram, but not the maximality of the group of arbitrary transformations of the parameters of a modern transformer. Complete criteria are established for explicitly given actions, together with exact obstructions to broader statements. In the next chapter these results are used to study the information accessible to actual computational operators. An experimental separation of the presence of information, the actual dependence of the computation on it, decodability, and the quality of subsequent reading in tasks of Markov prediction is given in \cite{p03-karydas2026}.

\section{Laws of Operation of the Invariant Structures of an Abstract Causal Transformer}\label{p03b:chapter}

In the second chapter we studied the algebraic structure of language and established
the laws of composition of semantic patterns. In the third chapter we singled out the
invariants of the intermediate representations of a transformer. We now turn to
the algebraic structure of the computations themselves.

Under what conditions do operations on intermediate representations induce
operations on their invariants? We first determine which invariants
can be recovered from the result of the action of each of the operators
under consideration. This leads us to a second classification of invariant structures~---
by their accessibility to the computational operators of the transformer.

In the course of a deterministic computation, the amount of information about the input data
does not increase. In what sense, then, do new
structures arise in the course of computation? A feature whose extraction at one step required a
nonlinear transformation may at the next step already be accessible
to a linear read. Having fixed a class of admissible reads, we shall be able to determine
at which step a given function first becomes accessible
in this class.

The ensemble character of computation plays an essential role here.
Recovering an invariant may require a joint read of
the results of several operations. Moreover, the same
elements of the network may take part simultaneously in the execution of different
functions, and the same function may be executed by different combinations of
elements. To describe this organization of computation we introduce the notion of a
\emph{functional ensemble}.

We study the interaction of functional ensembles, the stability
of the structures that arise in this way, and the conditions for their transfer to subsequent
steps of computation. We also consider the inverse problem. Which invariants
of the intermediate representations can be recovered from the output of the transformer?

The central theorem of the chapter establishes the completeness of the operational system
of invariant structures. For a fixed computation graph and given
families of invariants and observations, this system is unique up to
isomorphism. In what follows we shall be able to relate the algebra of ensembles
of semantic patterns to the algebra of actions of functional ensembles of the transformer.

This chapter studies which of the invariant structures of Chapter~\ref{p03a:chapter} are accessible to the actual operators of a fixed transformer instance and by which laws these structures are transformed in the course of the computation. The main object of the chapter is the observation factor, that is, the partition of the domain of probes into classes on which the observation takes a single value. Subsection~\ref{p03b:b1} introduces observations, their factors, and the common factor of an independently given classifier and an actual observation. Subsection~\ref{p03b:b2} considers joint observations of several ports, the carriers that are sufficient for a target signature, and the equality relations of the results of eight classes of operators. Subsection~\ref{p03b:b3} establishes when an actual partial operation descends to factors and derives the laws of composition and the contextual, stochastic, and equivariant laws. Subsection~\ref{p03b:b4} describes the formation of new functions in a given class of readings, the order of interaction, and functional ensembles. Subsection~\ref{p03b:b5} gives quantitative estimates of stability, sensitivity, and transport. In Subsection~\ref{p03b:b6} the domain of probes is extended, and extensions of factors and consistent interventions are studied. Subsection~\ref{p03b:conclusion} combines these results into the theorem on the completeness of the operational system of invariant structures (Theorem~\ref{p03b:b-full}).

In doing so we need to distinguish the structure of a single physical realization from the general system of operations that different joint configurations may realize. Therefore joint factors are considered on attained complete types (Definition~\ref{p03b:alg-joint}), and the descent of partial maps is extended to relations of actual actions (Definition~\ref{p03b:alg-relation}). Numerical measures of interaction are constructed for the complete response of the receiving operator (Definition~\ref{p03b:d-probes}) and do not require that the components of the computation (Section~\ref{ltint:p00:mechanisms}) be physically independent.

\subsection{Algebra of Operational Factors}\label{p03b:b1}

First the domain of probes, observations, and responses are introduced (Definition~\ref{p03b:d-probes}), then the observation factor and the operations on equivalence relations (Definitions~\ref{p03b:d-observation} and~\ref{p03b:d-lattice}). After that the complete classifier and the common factor are introduced (Definitions~\ref{p03b:d-classifier} and~\ref{p03b:d-common}). Theorem~\ref{p03b:b1-1} describes the common factor, Theorem~\ref{p03b:b1-2} gives its finite form and the selection of functions of a given class, and Proposition~\ref{p03b:b1-3} shows that these objects are transported under compatibility with the graph.

To compare different observations of one computation, they must be considered on one and the same set of inputs. This set is the domain of probes: a collection of admissible objects, each of which carries an unchanging label. The output types of observations may differ, since what is compared is not the values themselves but which probes an observation distinguishes.

\begin{definition}[Domain of probes, observation, and response]\label{p03b:d-probes}
Fix the parameters~$\theta$ of a single transformer instance and its computation graph with node types (Definition~\ref{ltint:p00:f01}); such a graph is called a \emph{typed computation graph}.
\begin{itemize}
 \item A probe is defined in Definition~\ref{p03a:probe} as an input on which the values of readers are compared. In this chapter a \emph{probe} is any admissible object of comparison, an input or a state of the instance, carrying an unchanging label. The \emph{domain of probes} is a nonempty set~$D$ of labels of the probes under consideration; a probe and its label are denoted by one letter~$d$.
 \item An \emph{observation} is a map $f:D\to f(D)$ onto its \emph{attained image} $f(D)=\{f(d):d\in D\}$. For fixed parameters an observation in the sense of Definition~\ref{ltint:p00:f07} defines exactly such a map of the domain of inputs.
 \item A \emph{port} is a site of the computation graph at which the result of an operator is taken. An observation is called \emph{actual} if its value on a probe~$d$ is the result of an actual operator of the graph on this probe. A \emph{reading} is the computation of a function of the result of a port.
 \item A \emph{receiving operator} is an actual operator to whose input the data under consideration are delivered. A \emph{response} is the value of a declared subsequent observation as a function of the probe and of the other arguments, and the \emph{complete response} of a receiving operator is its whole result with all its inputs taken into account.
 \item A \emph{physical slot} is a separate block of state coordinates in which a value is stored.
\end{itemize}
The external arguments and the retained bypass branches that are needed for the response under consideration are included in the complete live boundary of the computation (Definition~\ref{ltint:p00:boundary}).
\end{definition}

On a common domain of probes different observations can be compared, even when their output types differ.

An observation is significant not through its values but through which probes it distinguishes. This is described by the equality relation of its values and by the algebra of functions that are constant on the classes of this relation: a function from such an algebra is computed from the value of the observation.

\begin{definition}[Observation factor]\label{p03b:d-observation}
Let $f:D\to f(D)$ be an observation. Put
\[
 E_f=\{(d,d')\in D^2:f(d)=f(d')\},
\]
\[
 \mathcal A(f)=\{h:D\to\mathbb R:\
                (d,d')\in E_f\Rightarrow h(d)=h(d')\}.
\]
Here
\begin{itemize}
 \item $E_f$ is the \emph{equality relation} of the observed values; its classes are called the \emph{fibers} of the observation~$f$ on the domain of probes;
 \item $\mathcal A(f)$ is the \emph{factor algebra}, that is, the real algebra of all functions that are constant on the classes of~$E_f$.
\end{itemize}
The \emph{factor} of the observation~$f$ is the set of classes $D/E_f$ together with the natural map $D\to D/E_f$. A function $h:D\to\mathbb R$ is called \emph{accessible through}~$f$ if $h\in\mathcal A(f)$, that is, if $h=j\circ f$ for some function~$j$ on~$f(D)$.
\end{definition}

The fiber of an observation on the domain of probes should be distinguished from the fiber of an observation in the parameter space (Definition~\ref{ltint:p00:src:a08:def:orbit}): here the parameters are fixed, and the probe varies.

\begin{example}
Let $D=\{-1,1\}^2$ and $f(u,v)=u$. Then $E_f$ consists of the pairs of probes with the same first coordinate, the fibers of~$f$ are the sets $\{(1,1),(1,-1)\}$ and $\{(-1,1),(-1,-1)\}$, and $\mathcal A(f)$ consists of the functions of the form $h(u,v)=j(u)$. The function $uv$ is not accessible through~$f$: on the probes $(1,1)$ and $(1,-1)$ it takes different values.
\end{example}

The equality relations of different observations have to be compared and combined. Two operations serve this purpose. The first distinguishes the probes that are distinguished by at least one of the two relations. The second glues together the probes that are connected by a chain of gluings of both relations.

\begin{definition}[Operations on equivalence relations]\label{p03b:d-lattice}
For equivalence relations $E$ and~$H$ on~$D$ put
\[
 E\wedge H=E\cap H,
\]
and denote by $E\vee H$ the smallest equivalence relation containing both relations. Here
\begin{itemize}
 \item $E\wedge H$ is the \emph{common refinement} of the relations $E$ and~$H$;
 \item $E\vee H$ is the \emph{joint closure} of the relations $E$ and~$H$: probes $d$ and~$d'$ are equivalent with respect to it if and only if they are connected by a finite chain of probes in which every two adjacent probes are equivalent with respect to $E$ or with respect to~$H$.
\end{itemize}
The order on relations is given by inclusion: $E\subseteq H$ means that $E$ distinguishes all pairs of probes that are distinguished by~$H$.
\end{definition}

The invariant structures of Chapter~\ref{p03a:chapter} are defined independently of which operators of the transformer compute them. To find out what part of such a structure is accessible to an actual operator, the structure is specified by a map on the same domain of probes.

\begin{definition}[Complete classifier]\label{p03b:d-classifier}
Let one of the twelve families of invariant structures of Chapter~\ref{p03a:chapter} be given (Section~\ref{p03a:catalog}, Table~\ref{pci:tab:invariant-families}), together with a domain on which the completeness of its invariant has been proved. A \emph{complete classifier} of this family is an independently established map $I:D\to I(D)$ on this domain whose values on two probes coincide if and only if the probes are related by an admissible transformation of the family.
\end{definition}

Let $R:D\to R(D)$ denote a specific actual observation of the result of a single operator. We do not assume that such an operator performs an arbitrary reading of a function of its result.

The lattice of information factors and the maximal common variable are known from information theory \cite{p03b-gacs1973,p03b-delsol2024}. Below, their universal property is used for the joint consideration of the classifier and the actual computation port. The modern survey \cite[Sections~2.2, 2.8 and~3]{p03b-karakasis2026} also distinguishes the deterministic common part, the generative common information of Wyner, and the linear extraction of a common variable by means of canonical correlation. Here we use the deterministic factorization on a given domain of probes, without a probabilistic model or an entropy-maximization criterion.

The classifier and an actual observation distinguish probes differently. Their common part consists of everything that can be computed both from the value of the classifier and from the value of the observation. It is precisely this part of the invariant structure that is accessible to the operator.

\begin{definition}[Common factor]\label{p03b:d-common}
An observation $H:D\to H(D)$ is called a \emph{common factor} of the observations $I$ and~$R$ if $H=a\circ I=b\circ R$ for some maps $a:I(D)\to H(D)$ and $b:R(D)\to H(D)$. The \emph{maximal common factor} of the observations $I$ and~$R$ is the set of classes
\[
 K(I,R)=D/(E_I\vee E_R)
\]
together with the natural map $k:D\to K(I,R)$. Two observations $H$ and~$H'$ \emph{coincide up to a consistent bijection} if $H'=\beta\circ H$ for some bijection $\beta:H(D)\to H'(D)$.
\end{definition}

\begin{theorem}[Common factor]\label{p03b:b1-1}
Let $I$ and~$R$ be observations on~$D$, and let $k:D\to K(I,R)$ be the natural map of their maximal common factor.
\begin{enumerate}
 \item The algebra of the maximal common factor equals the intersection of the algebras:
 \[
  \mathcal A(k)=\mathcal A(I)\cap\mathcal A(R).
 \]
 \item There exist unique surjections $i:I(D)\to K(I,R)$ and $r:R(D)\to K(I,R)$ such that
 \[
  k=i\circ I=r\circ R.
 \]
 \item For every common factor $H:D\to H(D)$ there exists a unique surjection $h:K(I,R)\to H(D)$ satisfying $H=h\circ k$.
 \item Conversely, every observation of the form $H=h\circ k$ is a common factor of $I$ and~$R$.
 \item Hence $K(I,R)$ is unique up to a consistent bijection.
\end{enumerate}
\end{theorem}
\begin{proof}
\textit{Item~2.} The map $k$ is constant on the classes of both original relations. Consequently, the maps $i$ and $r$ are well defined by the value $k(d)$ at the corresponding representative. They are surjective onto the attained images and unique, since $I$ and~$R$ are surjective onto $I(D)$ and~$R(D)$.

\textit{Item~3.} A common factor $H$ is constant on $E_I$ and on $E_R$ if and only if it is constant on chains of these relations, that is, on $E_I\vee E_R$. Hence $h([d])=H(d)$ is well defined and unique.

\textit{Item~4.} By Item~2 we have $h\circ k=(h\circ i)\circ I=(h\circ r)\circ R$.

\textit{Item~1.} Applying Items~3 and~4 to real-valued functions, we obtain the equality of the algebras.

\textit{Item~5.} The mutual quotient maps of any two objects with the universal property of Items~2--4 are inverse to each other by uniqueness.
\end{proof}

\begin{corollary}\label{p03b:b1-c1}
Let $I$ and~$R$ be observations on~$D$.
\begin{enumerate}
 \item All the information of the classifier $I$ is preserved in $R$, that is, $I$ is accessible through~$R$, if and only if $E_R\subseteq E_I$.
 \item There is no nonconstant common factor if and only if $E_I\vee E_R=D^2$.
 \item If $R'$ is determined through $R$, then $E_R\subseteq E_{R'}$, and hence there is a natural surjection $K(I,R)\to K(I,R')$.
\end{enumerate}
\end{corollary}
\begin{proof}
\textit{Item~1.} The equality $I=a\circ R$ for some map~$a$ holds exactly when $I$ is constant on the fibers of~$R$, that is, when $E_R\subseteq E_I$.

\textit{Item~2.} By Theorem~\ref{p03b:b1-1}, every common factor passes through $K(I,R)$, and this factor is constant exactly when $E_I\vee E_R=D^2$.

\textit{Item~3.} From $R'=c\circ R$ it follows that $E_R\subseteq E_{R'}$; therefore $E_I\vee E_R\subseteq E_I\vee E_{R'}$, and every class of the first relation lies in a class of the second.
\end{proof}

These statements require neither finiteness, nor linearity, nor regularity. However, for a bounded class of output functions, the existence of an information factor does not yet mean that it is representable in this class.

On a finite domain of probes the maximal common factor is computed explicitly. Moreover, one usually considers not all functions but a given linear class of candidate functions, for example the functions accessible to a linear reading (Definition~\ref{p03a:d3}). Then one must select those candidates that are accessible through the actual observation.

\begin{definition}[Bipartite graph of probes and selection in a class of candidates]\label{p03b:d-selection}
Let $D$ be finite, $|D|=n$.
\begin{enumerate}
 \item The \emph{bipartite graph of probes} of the observations $I$ and~$R$ is the graph with two labeled vertex sets $I(D)$ and $R(D)$ in which every label $d$ defines an edge between $I(d)$ and $R(d)$.
 \item The \emph{candidate space} is a linear space $V\subseteq\mathbb R^D$ of dimension $p$. A matrix $B\in\mathbb R^{n\times p}$ whose columns form a basis of~$V$ is called a \emph{basis matrix}.
 \item The \emph{contrast matrix} $C_R$ of the observation~$R$ is constructed as follows: in each fiber of $R$ a root $d_0$ is chosen, and for all the other labels~$d$ of this fiber the rows $e_d^\top-e_{d_0}^\top$ are included in $C_R$.
 \item The \emph{selected class} is the space $V^R$ of candidates accessible through~$R$.
 \item If only a class $W\subseteq\mathbb R^{R(D)}$ of result functions is admitted, its \emph{preimage} is the space $R^*W$, where $R^*w=w\circ R$.
\end{enumerate}
Here $e_d\in\mathbb R^D$ is the standard basis vector of the label~$d$.
\end{definition}

\begin{theorem}[Finite form of the common factor and selection of a given class]\label{p03b:b1-2}
Let $D$ be finite, $|D|=n$.
\begin{enumerate}
 \item The classes of $K(I,R)$ are in one-to-one correspondence with the connected components of the bipartite graph of probes, and
 \[
  \dim\mathcal A(k)=\#\{\text{connected components}\}.
 \]
 \item For a candidate space $V$ with basis matrix~$B$
 \[
  V^R:=V\cap\mathcal A(R)=B\ker(C_RB),
 \]
 \[
  \dim V^R=p-\operatorname{rank}(C_RB).
 \]
 \item If only a class $W\subseteq\mathbb R^{R(D)}$ of result functions is admitted, the exact class of representable functions equals $V\cap R^*W$.
\end{enumerate}
\end{theorem}
\begin{proof}
\textit{Item~1.} A chain of adjacent edges in the bipartite graph corresponds exactly to a chain of relations $E_I$ and $E_R$ on the labels. The indicators of the components form a basis of the algebra of the common factor.

\textit{Item~2.} The condition $C_R f=0$ is equivalent to the constancy of $f$ on each fiber of $R$: it suffices to compare the values with the chosen root. Writing $f=Bc$, we obtain $C_RBc=0$. The injectivity of $B$ and the rank--nullity theorem give the dimension formula.

\textit{Item~3.} The statement follows from the definition of the preimage of a function; the map $R^*$ is injective because $R$ is surjective onto its image.
\end{proof}

For $V=\mathcal A(I)$ the rank formula returns the number of connected components. For a smaller class it computes precisely its accessible part, and not the entire information algebra. The graph construction of the common factor is a finite version of the common variable of G\'acs and K\"orner \cite[Section~2, Definition~5, Formula~(3), p.~151]{p03b-gacs1973}.

\begin{example}
Let $D=\{1,2,3\}$, $I(1)=I(2)=a$ and $I(3)=b$. If $R(1)=x$ and $R(2)=R(3)=y$, then the bipartite graph of probes has the edges $a$--$x$, $a$--$y$ and $b$--$y$ and is connected. Hence the maximal common factor is constant, although neither $I$ nor $R$ is constant. If, on the other hand, $R(1)=R(2)=x$ and $R(3)=y$, then the edges $a$--$x$ and $b$--$y$ form two components, and $K(I,R)$ has two classes.
\end{example}

Compatibility of the computation graph renames the labels of probes and the values of observations. The following proposition shows that the common factor and the selected class are transported under this renaming.

\begin{proposition}[Canonicity under compatibility with the graph]\label{p03b:b1-3}
Let a bijection of labels $a:D\to D'$ and bijections of images $i:I(D)\to I'(D')$, $r:R(D)\to R'(D')$ satisfy
\[
 I'\circ a=i\circ I,\qquad R'\circ a=r\circ R.
\]
\begin{enumerate}
 \item The map $[d]\mapsto[a(d)]$ defines a consistent bijection of the common factors.
 \item This bijection transports the algebras of the common factors and their universal arrows.
 \item If $V'=\{f\circ a^{-1}:f\in V\}$, then the selected class $V^R$ is also transported, and in the finite case so is its dimension.
\end{enumerate}
\end{proposition}
\begin{proof}
\textit{Item~1.} The bijection $a$ transports both equality relations and, consequently, their joint closure. The inverse map is obtained from $a^{-1}$.

\textit{Items~2 and~3.} Constancy of a function on fibers and linear dependences are preserved under composition with a bijection of labels.
\end{proof}

For a bounded class of output functions, the class itself must be transported. The theorem on the transport of admissible continuations of Rosario Freytes \cite[Section~5.2, Theorem~8]{p03b-freytes2026v4} separates this question from the coincidence of information factors: the same information does not guarantee the same set of computable continuations. This isomorphism by itself does not align physical slots, metrics, or admissible interventions (Definition~\ref{ltint:p00:f11}). They must be transported together with the corresponding labeling of the computation graph (Definition~\ref{p03a:d4}).

\subsection{Joint Invariant Systems}\label{p03b:b2}

First the contract, the joint type of states, and the standard actions are introduced (Definitions~\ref{p03b:d-contract}, \ref{p03b:alg-joint} and~\ref{p03b:d-action}), then the signature, the joint observation, and the law of joint reading (Definition~\ref{p03b:d-signature}, Theorem~\ref{p03b:b2-1}). After that the carriers of a target signature are introduced and the complete interval of sufficient carriers is described (Definition~\ref{p03b:d-carrier}, Theorem~\ref{p03b:b2-2}), followed by coalitions of ports (Definition~\ref{p03b:d-coalition}, Lemma~\ref{p03b:l-coalition}) and selection in a relative space (Definition~\ref{p03b:d-relative}, Lemmas~\ref{p03b:l-relative} and~\ref{p03b:l-generic}). Then the orbit factor of an actual reading is described (Theorem~\ref{p03b:b2-3}) and criteria of accessibility of linear and quadratic functions are given (Lemma~\ref{p03b:l-quadratic}). At the end of the subsection the equality relations of the results of eight classes of operators are computed.

The components of the computation are specified by Definitions~\ref{ltint:p00:f03}, \ref{ltint:p00:f04} and~\ref{ltint:p00:f05}. Here we study not their architectural definition but the structure of the joint readings that they realize.

The common factor of a single port does not always contain all the structure that is available to a joint computation. The intersection of the equality relations of a family of observations is also used in \cite[Sections~6.2--6.3]{p03b-freytes2026v4}; there it characterizes the simultaneous factorization of all members of the family, but not necessarily a physically existing joint reading. We first establish the law of joint reading and the exact interval of sufficient carriers, and then consider which equality relations arise in the actual components of the computation.

In the work of Gottwald and Braun \cite[Definitions~1--2, Lemma~3, Proposition~4]{p03b-gottwald2026}, the lattice of partitions is used to distinguish common, merged, and jointly obtained information. Their quantitative decomposition refers to the Bayes risk and to partitions by the conditional laws of the target quantity. Here we compare the exact common factors of an independently given classifier and of actual observations without choosing a law or a loss function. The coincidence of the lattice apparatus does not identify these two decompositions.

The statements of this chapter apply not to an arbitrary computation but to operators and procedures that satisfy conditions declared in advance. Such conditions are called a contract (Definition~\ref{p03a:contract}), and in this chapter the notion of a contract is made precise.

\begin{definition}[Contract and reading contract]\label{p03b:d-contract}
A contract is defined in Definition~\ref{p03a:contract} as an explicitly declared condition on the operators of the profile on which the proof relies. In this chapter a \emph{contract} is a set of such conditions declared in advance under which a statement applies, and the conditions may be imposed not only on an operator but also on a procedure or an intervention. A contract specifies the class of admissible operations, their domain, the admissible inputs, the observable outcomes and their statuses, including the provided undefinedness. A \emph{reading contract} is a contract that fixes the reading operator and the data that it needs at its input.
\end{definition}

\begin{example}
The contract of an affine reading requires that on the declared domain of probes the operator have the form $x\mapsto Ax+b$ with fixed $A$ and~$b$. The criterion of equality of results derived from this contract (Proposition~\ref{p03b:b2-4}) does not apply to an operator outside this class.
\end{example}

A joint reading uses the data of several sites of the computation at once. Therefore the domain on which its arguments are considered must first be made precise. Such an argument is not a collection of separately taken states but their jointly admissible configuration: common physical data enter it once, and not all combinations of separate values are attainable.

\begin{definition}[Joint type of states]\label{p03b:alg-joint}
Fix an instance, a site of the computation, that is, a boundary or a port of the graph, and a reading contract. A \emph{complete live configuration} is the part of the complete state (Definition~\ref{ltint:p00:boundary}) that contains all the live arguments needed by the reader. A configuration is called \emph{attained} if it occurs on some probe. Denote by $X_i$ the set of attained complete live configurations of type~$i$. The type includes:
\begin{itemize}
 \item the format, that is, the dimensions and the layout of the data;
 \item the horizon, that is, the number of subsequent steps that the type takes into account;
 \item the compatible roles, that is, the places of the arguments in subsequent operations;
 \item the data needed by the reader.
\end{itemize}
If several roles are considered, $X_I$ denotes the set of their jointly admissible configurations, with common physical data included once. This set is called the \emph{joint type}.
\end{definition}

A joint type need not be a product of the sets of configurations of the separate roles. Term graphs (Definition~\ref{p01:d06}) label probes but do not add a research label to a physical argument.

Operations of the instance act on joint types. Some of them are performed in the ordinary computation, others are introduced by the researcher for verification, and these two kinds must be distinguished.

\begin{definition}[Standard action and diagnostic substitution]\label{p03b:d-action}
A \emph{partial map} $F:X_i\rightharpoonup X_j$ is a map defined on a subset of the set~$X_i$, which is called its domain. A \emph{standard action}~$a$ from type $i$ to type $j$ is an operation that the instance performs in the ordinary computation; it defines a partial map $F_a:X_i\rightharpoonup X_j$ on its actual domain. A \emph{diagnostic substitution} is a partial map on the same complete types that differs from a standard action in its contract.
\end{definition}

In particular, the assembly of several previously obtained operands is a partial action if their joint data and format actually admit such an assembly. For independently variable roles, the setting on compatible tuples of Theorem~\ref{p03b:b3-1} is restored. For overlapping roles, the joint type is considered as a whole.

Several ports can be read jointly. A joint observation distinguishes two probes if at least one port distinguishes them. Therefore its common factor with the classifier may contain more structure than all the separate common factors taken together.

\begin{definition}[Signature and joint observation]\label{p03b:d-signature}
A \emph{signature} is an observation on~$D$ whose values serve as labels of classes of probes. For a family of observations $(R_j)_{j=1}^m$ and $J\subseteq\{1,\ldots,m\}$ the \emph{joint observation} is the tuple $R_J=(R_j)_{j\in J}$; for empty $J$ it is the constant observation. The \emph{joint signature} of a family of signatures is their tuple considered as a single signature.
\end{definition}

\begin{theorem}[Joint reading]\label{p03b:b2-1}
Let $(R_j)_{j=1}^m$ be a family of observations, $J\subseteq\{1,\ldots,m\}$, and let $I$ be a complete classifier.
\begin{enumerate}
 \item The equality relation and the maximal common factor of the joint observation are
 \[
  E_{R_J}=\bigcap_{j\in J}E_{R_j},
 \qquad
  K(I,R_J)=D/\left(E_I\vee\bigcap_{j\in J} E_{R_j}\right).
 \]
 \item For $J\subseteq J'$ there is a canonical surjection $K(I,R_{J'})\to K(I,R_J)$, and these surjections are consistent under successive inclusions.
 \item The joint signature of the separate factors $(K(I,R_j))_{j\in J}$ is determined through $K(I,R_J)$, that is, it is accessible through its natural map.
 \item The converse determination is possible if and only if
 \[
  E_I\vee\bigcap_{j\in J}E_{R_j}
    =\bigcap_{j\in J}(E_I\vee E_{R_j}).
 \]
\end{enumerate}
\end{theorem}
\begin{proof}
\textit{Item~1.} Equality of tuples is equivalent to equality of each component; the second formula follows from the first and Definition~\ref{p03b:d-common}.

\textit{Item~2.} Monotonicity of the operations on relations gives the stated quotient maps; their consistency follows from uniqueness.

\textit{Item~3.} The equality relation of the joint signature of the separate factors is the right-hand side of the last equality. The left-hand side is contained in the right-hand side.

\textit{Item~4.} The reverse inclusion is equivalent to the existence of an inverse quotient map.
\end{proof}

\begin{example}
Let $D=\{-1,1\}^2$, $I(u,v)=uv$, $R_1(u,v)=u$ and $R_2(u,v)=v$. Both individual common factors are constant, whereas the joint factor coincides with $I$ up to a bijection. Therefore an independent selection by separate ports may lose all the structure that is available to the joint computation. If an actual node computes $uv$, it forms a new representable component but does not increase the complete information of the joint input.
\end{example}

A particular applied version of the joint signature is studied by Ma et al. \cite[Appendices~C.1 and Q.1--Q.2, Formulas~(S1)--(S3)]{p03b-ma2026forked}: hidden states are compared by the distributions of responses to given future operations. Under exact equality of such signatures, adding operations refines the factor. However, completeness with respect to all possible future operations does not follow from a bounded catalog of operations. Here the joint reading is additionally compared with an independently given invariant and its common factors. The results of the empirical recovery of the interface in the cited work do not replace this general algebraic criterion.

A target signature specifies which distinctions of probes must be preserved. A carrier is an intermediate observation that can store these distinctions: it is computed from the actual result and is itself sufficient for recovering the signature. The following definition separates these two requirements.

\begin{definition}[Accessibility, sufficiency, and invariance of a carrier]\label{p03b:d-carrier}
Let $P:D\to P(D)$ be an independently given \emph{target signature}. A \emph{carrier} is an observation $J:D\to J(D)$ considered as a possible store of the distinctions of the signature.
\begin{itemize}
 \item A carrier is called \emph{accessible through $R$} if $J=j\circ R$ for some map~$j$.
 \item A carrier is called \emph{sufficient for $P$} if $P=p\circ J$ for some map~$p$.
 \item A carrier is called \emph{invariant with respect to $I$} if, in addition, it is determined through $I$, that is, it is accessible through~$I$.
\end{itemize}
A carrier considered up to a bijection of the attained image is called \emph{abstract}. The set of abstract accessible and sufficient carriers is called the \emph{interval of sufficient carriers}.
\end{definition}

Statistical sufficiency and the elimination of nuisance variables are considered, in particular, by Achille and Soatto~\cite[Proposition 3.1]{p03b-achille2018}. Here sufficiency and invariance are defined by exact factorizations on the declared domain, without a choice of distribution and without identifying invariance with information minimality.

\begin{theorem}[Complete interval of sufficient carriers]\label{p03b:b2-2}
Let $R$ be an actual observation, $P$ a target signature, and $I$ a complete classifier.
\begin{enumerate}
 \item All accessible and sufficient carriers, up to bijections of attained images, correspond exactly to the relations
 \[
  E_R\subseteq E_J\subseteq E_P,
 \]
 or, equivalently,
 \[
  \mathcal A(P)\subseteq\mathcal A(J)\subseteq\mathcal A(R).
 \]
 \item The interval is nonempty if and only if $E_R\subseteq E_P$.
 \item If the interval is nonempty, its extreme carriers are $R$ and $P$.
 \item For invariant carriers the lower bound of the relations is replaced by $E_R\vee E_I$.
 \item On a finite $D$ with a nonempty interval, that is, when $E_R\subseteq E_P$, the number of abstract accessible and sufficient carriers equals
 \[
  \prod_{s\in P(D)}\operatorname{Bell}(n_s),
 \]
 where $n_s$ is the number of distinct values of $R$ in $P^{-1}(s)$, and $\operatorname{Bell}(n_s)$ is the number of partitions of a set of $n_s$ elements.
 \item For invariant carriers with a nonempty interval, that is, when $E_R\vee E_I\subseteq E_P$, $k(I,R)$ is used in place of $R$ in Item~5.
\end{enumerate}
\end{theorem}
\begin{proof}
\textit{Item~1.} Both factorizations are equivalent to the stated inclusions of relations. Every intermediate relation is realized by a map onto the set of classes; two maps with the same equality relation are related by a unique bijection of images.

\textit{Items~2 and~3.} The inclusions of Item~1 are compatible exactly when $E_R\subseteq E_P$, and then they are satisfied by the carriers $R$ and~$P$.

\textit{Item~5.} In the finite case each value of $R$ belongs to a unique target class. Admissible partitions may coarsen the values independently within each such class, but cannot merge different classes. The product of Bell numbers follows.

\textit{Items~4 and~6.} The case of an invariant carrier is obtained from Theorem~\ref{p03b:b1-1}.
\end{proof}

\begin{example}
Let $D=\{1,2,3,4\}$, let the signature $P$ take the value $s$ on the probes $1,2$ and the value $s'$ on the probes $3,4$, and let the observation $R$ be injective. Then each class of the signature contains two values of $R$, and the number of abstract accessible and sufficient carriers equals the product of two Bell numbers of two, that is, four. These are the carrier $R$ itself, the carrier that glues the probes $1$ and~$2$, the carrier that glues the probes $3$ and~$4$, and the signature $P$.
\end{example}

The interval describes information possibilities, and not the set of physical realizations. The independent signature $P$ need not have a semantic interpretation. Sufficiency also does not establish the actual causal use of a carrier.

For linear structural causal models, Di Poce et al.~\cite[Theorem~1, Formulas~(11)--(14)]{p03b-dipoce2026} obtain a constructive abstraction of the causal effect for a given partition of the variables into disjoint blocks: when the effect vector is nonzero in every block, the normalized columns of the map are determined up to signs. This is a special linear problem with an additional requirement of causal consistency, whereas here the interval covers all abstract sufficient carriers for the given observation and target factor. The interval itself does not ensure the existence of such a constructive abstraction.

Consider the particular case in which the target signature specifies the conditional law of the next token. Then informational sufficiency coincides with predictive sufficiency: the conditional law must not vary on the fibers of the representation (on the domain of positive probability). Chedid \cite[Sections~7.1, 7.3--7.4]{p03b-chedid2026} applies this criterion to attention and separately considers the error of the learned output map. In the interval considered here the signature is arbitrary. The existence of an abstract factorization also does not assert that the actual output map realizes it.

Factors are described by equivalence relations, and algebras of functions by subalgebras of $\mathbb R^D$. The following lemma shows that on a finite domain the second description is no richer than the first.

\begin{lemma}[Subalgebras of functions on a finite domain]\label{p03b:l-subalgebra}
On a finite set $D$ all unital real subalgebras of $\mathbb R^D$ are algebras of factors.
\end{lemma}
\begin{proof}
Equality of the values of all functions of the subalgebra defines a partition. For each class and any other class there is a function that distinguishes them. Normalizing such functions and multiplying them over all the remaining classes, we obtain the indicator of the chosen class. Hence the subalgebra contains all functions on the partition.
\end{proof}

For infinite $D$ an arbitrary subalgebra need not be the complete algebra of a factor.

If there are several actual ports, the target signature may be preserved not by each port separately but only by their collection. Minimal such collections show which ports are necessary jointly.

\begin{definition}[Separable pairs and coalitions]\label{p03b:d-coalition}
An \emph{observation catalog} is a finite family of actual observations $R_j$. For an observation catalog and a target signature $P$ introduce the sets of separable pairs
\[
 \Delta_P=\{(d,d'):P(d)\ne P(d')\},\qquad
 \Delta_j=\{(d,d'):R_j(d)\ne R_j(d')\}.
\]
Here
\begin{itemize}
 \item $\Delta_P$ is the set of \emph{target pairs}, that is, pairs of probes with different values of the signature;
 \item $\Delta_j$ is the set of pairs distinguished by the observation $R_j$.
\end{itemize}
A \emph{coalition} is a set $J$ of indices of the observation catalog, and its elements are \emph{members}. A coalition is called \emph{sufficient} if the joint observation $R_J$ is sufficient for $P$, and \emph{inclusion-minimal} if it is sufficient and no proper part of it is sufficient.
\end{definition}

\begin{lemma}[Sufficient and minimal coalitions]\label{p03b:l-coalition}
Let an observation catalog $(R_j)$ and a target signature~$P$ be given.
\begin{enumerate}
 \item A coalition $J$ is sufficient if and only if $\Delta_P\subseteq\bigcup_{j\in J}\Delta_j$.
 \item A coalition is inclusion-minimal if and only if it is sufficient and each of its members distinguishes at least one target pair that the other members do not distinguish.
\end{enumerate}
\end{lemma}
\begin{proof}
Both items follow directly from the condition $E_{R_J}\subseteq E_P$.

\textit{Item~1.} By Theorem~\ref{p03b:b2-1} a pair of probes does not lie in $E_{R_J}$ exactly when some member distinguishes it. Hence the condition $E_{R_J}\subseteq E_P$ means that every target pair lies in some $\Delta_j$.

\textit{Item~2.} A superset of a sufficient coalition is sufficient. Hence a sufficient coalition is minimal exactly when it ceases to be sufficient after the removal of any member, that is, by Item~1 some target pair is distinguished only by this member.
\end{proof}

On a finite consistent table this criterion of a minimal coalition coincides with the relative reduct of rough set theory: the Skowron--Rauszer discernibility matrix and its specialization for different target classes are described by Miao et al. \cite[Definitions~8, 10--11, Theorems~1, 3 and Formula~(11)]{p03b-miao2009}. Consistency of the complete table here means that the complete observation catalog distinguishes all target pairs. In its absence there is no sufficient coalition, although a relative reduct in another sense may still exist. Inclusion-minimality should not be identified with minimality with respect to a given cost.

The selection of invariants can also be carried out with respect to a target class. The complete class of functions that are simultaneously accessible through $R$, $I$ and~$P$ has the form $\mathcal A(I)\cap\mathcal A(R)\cap\mathcal A(P)$. On a finite table, for a basis $B$ of the space $V\cap\mathcal A(I)$, the part of this class in the candidate space $V$ equals
\[
 B\ker\left(\begin{bmatrix}C_R\\C_P\end{bmatrix}B\right),
\]
where $C_P$ is the contrast matrix of the signature $P$, constructed according to Definition~\ref{p03b:d-selection}.

Often a function is compared not by itself but up to a given subspace, for example the constants or the previously accessible functions. Then the object of study is the class of the function modulo this subspace. Here two properties must be distinguished: the existence of at least one representative of the class with the required properties, and the presence of these properties in all its representatives.

\begin{definition}[Relative space]\label{p03b:d-relative}
Let $U\subseteq W\subseteq\mathbb R^D$ be linear spaces, let $q:W\to W/U$ be the quotient map, and let $\mathcal C\subseteq\mathbb R^D$ be a linear class. Here
\begin{itemize}
 \item $W/U$ is the \emph{relative space}, its elements are called \emph{relative classes}, and the elements of the class $w+U$ are its \emph{representatives};
 \item $U$ is the \emph{denominator} of the relative space, that is, the subspace of functions up to which the comparison is made;
 \item $q$ is the \emph{quotient map}, which assigns to a function its relative class;
 \item $\mathcal C$ is the \emph{requirement class}, which specifies all the requirements imposed simultaneously on the representatives.
\end{itemize}
\end{definition}

\begin{example}
Let $D$ be finite, let $U$ be the space of constant functions, $U\subseteq W$, and let $\mathcal C$ be the space of functions with zero sum of values. Every class $w+U$ contains the representative $w-\bar w$ from $\mathcal C$, where $\bar w$ is the mean value of the function~$w$. However, not all representatives of the class lie in $\mathcal C$, since nonzero constants do not belong to $\mathcal C$.
\end{example}

\begin{lemma}[Representatives in the requirement class]\label{p03b:l-relative}
Let $U\subseteq W\subseteq\mathbb R^D$, and let $q$ and $\mathcal C$ be as in Definition~\ref{p03b:d-relative}.
\begin{enumerate}
 \item The classes having at least one representative in $\mathcal C$ form the space
 \[
  q(W\cap\mathcal C)=\big((W\cap\mathcal C)+U\big)/U
  \simeq (W\cap\mathcal C)/(U\cap\mathcal C).
 \]
 \item In the finite-dimensional case its dimension equals
 \[
  \dim(W\cap\mathcal C)-\dim(U\cap\mathcal C).
 \]
 \item For each class that already has a representative in $\mathcal C$, all representatives belong to $\mathcal C$ if and only if $U\subseteq\mathcal C$.
\end{enumerate}
\end{lemma}
\begin{proof}
\textit{Items~1 and~2.} The image of the restriction of $q$ to $W\cap\mathcal C$ equals the stated space, and its kernel equals $U\cap\mathcal C$.

\textit{Item~3.} If $w\in W\cap\mathcal C$, the set of representatives of its class is $w+U$, and the inclusion $w+U\subseteq\mathcal C$ is equivalent to the inclusion $U\subseteq\mathcal C$.
\end{proof}

For accessibility through $R$ and invariance only with respect to $P$ we take $\mathcal C=\mathcal A(R)\cap\mathcal A(P)$; then Lemma~\ref{p03b:l-relative} gives the space
\[
 \big((W\cap\mathcal A(R)\cap\mathcal A(P))+U\big)/U.
\]
For simultaneous invariance with respect to $I$ and $P$ we take $\mathcal C=\mathcal A(I)\cap\mathcal A(R)\cap\mathcal A(P)$; the same rule gives
\[
 \big((W\cap\mathcal A(I)\cap\mathcal A(R)\cap\mathcal A(P))+U\big)/U.
\]
If the whole of $W$ is already contained in $\mathcal A(I)$, these two relative spaces and the conditions on the denominator coincide. Otherwise simultaneous invariance may give a strictly smaller class.

A sufficient observation catalog distinguishes all target pairs jointly. It is natural to ask whether it can be replaced by a single scalar reading, that is, a linear combination of the observations of this catalog that distinguishes the same pairs. The answer is given through the set of coefficients for which the combination glues together at least one pair.

\begin{definition}[Forbidden coefficients]\label{p03b:b2:forbidden}
Let a finite linear catalog $r_1,\ldots,r_n$ of real observations distinguish each of the declared compared pairs $(a,b)$ of probes of different target classes. A coefficient vector $c\in\mathbb R^n$ \emph{distinguishes} a pair $(a,b)$ if the combination $\sum_jc_jr_j$ takes different values on the probes $a$ and~$b$. For each pair put $d_{ab}=(r_j(a)-r_j(b))_{j=1}^n$; this vector is nonzero, since the observation catalog distinguishes the pair. The \emph{forbidden hyperplane} of the pair $(a,b)$ is the set
\[
 H_{ab}=\{c\in\mathbb R^n:\ \textstyle\sum_j c_jd_{ab,j}=0\}
\]
of coefficients that do not distinguish this pair.
\end{definition}

\begin{lemma}[Distinguishing all pairs by a single linear combination]\label{p03b:l-generic}
Let $r_1,\ldots,r_n$ and the family of declared pairs be as in Definition~\ref{p03b:b2:forbidden}.
\begin{enumerate}
 \item A combination that distinguishes all declared pairs simultaneously exists if and only if the union of the forbidden hyperplanes does not cover the whole coefficient space.
 \item If the union of all forbidden hyperplanes has outer Lebesgue measure zero, then almost every coefficient vector distinguishes all declared pairs simultaneously.
 \item For a finite or countable family of pairs the union of the forbidden hyperplanes has measure zero.
\end{enumerate}
\end{lemma}
\begin{proof}
\textit{Item~1.} A coefficient vector distinguishes all declared pairs exactly when it lies in none of the forbidden hyperplanes.

\textit{Item~2.} Outside this union none of the differences vanishes, and the whole coefficient space is not a set of measure zero.

\textit{Item~3.} Each proper hyperplane has measure zero, and their countable union also has measure zero.
\end{proof}

A finite table is a special case of Item~3; finiteness of the observation catalog by itself is not sufficient. The measure-zero condition is sufficient for the existence of such a combination but not necessary. For example, for the observation of two coordinates of all points of $\mathbb R^2$ the observation catalog distinguishes all points, yet any scalar linear combination has a nonzero kernel.

The countable case agrees with the known probabilistic embedding theorem \cite[Theorems~1.4, 3.1]{p03b-baranski2020}: for a countable set of observation vectors one can take a discrete probability measure with positive mass at every point, and then the subset of full measure coincides with the whole set. The theorem of the authors admits more general sets, but for an arbitrary measure it guarantees injectivity only on a subset of full measure. Here all the declared comparisons are preserved, and not merely almost all inputs. In the theory of analog compression, the probabilistic property of the kernel is studied directly by Stotz et al.~\cite[Proposition~1, Corollary~1]{p03b-stotz2017} and Alberti et al.~\cite[Proposition~II.1]{p03b-alberti2019}: a small lower (respectively, modified lower) Minkowski dimension of the set of nonzero differences ensures that it does not intersect the kernel of almost every linear measurement. This is a known sufficient geometric criterion. In the present statement the condition is formulated directly through the set of forbidden coefficients and does not require the choice of a dimension estimate.

Faghihi and Saki \cite[Theorems~2.1, 2.4, Proposition~4.1]{p03b-faghihi2026} consider observations distorted by an arbitrary group action: targets that are recoverable under all distortions must be constant on orbits. For a Borel maximal invariant on standard Borel spaces they establish a measurable factorization. Their Proposition~4.1 also distinguishes independent actions on the components from one common diagonal action: componentwise completeness does not guarantee joint completeness. Below we additionally take into account the equality relation of the actual reading, which may not admit an induced action.

If the classifier is given by the orbits of a group action, the common factor can be described through orbits on the image of the observation. For this the action must be transported to the values of the observation.

\begin{definition}[Induced action and orbit factor]\label{p03b:b2:orbital}
Let a group $G$ act on $D$ by bijections (Definition~\ref{ltint:p00:f07}), and let $I$ be a complete classifier of its orbits, that is, a map whose values on two probes coincide exactly when the probes lie in one orbit (Definition~\ref{ltint:p00:src:a08:def:orbit}). The action is \emph{induced} on $R(D)$ if the formula $g\cdot R(d)=R(gd)$ correctly defines an action of $G$ on $R(D)$. In this case the set of orbits of the induced action is called the \emph{orbit factor} $R(D)/G$.
\end{definition}

\begin{theorem}[Orbit factor of an actual reading]\label{p03b:b2-3}
Let a group $G$ act on $D$ by bijections, and let $I$ be a complete classifier of its orbits.
\begin{enumerate}
 \item The action is induced on $R(D)$ by the formula $g\cdot R(d)=R(gd)$ if and only if
 \[
  R(d)=R(d')\ \Longrightarrow\ R(gd)=R(gd')
 \]
 for all admissible labels and $g\in G$.
 \item In this case $K(I,R)$ coincides with the orbit factor $R(D)/G$.
 \item Let the domain of probes be a complete real space $V$, let $g(x)=L_gx+b_g$ be an affine action, and let $R(x)=Ax+c$ be an affine reading. Denote
 \[
  N=\ker A,\qquad W=\operatorname{span}_{g\in G} L_gN.
 \]
 Here $N$ is the kernel of the linear part of the reading, and $W$ is the \emph{saturation of the kernel}, that is, the linear span of all the subspaces $L_gN$. Then, regardless of the existence of an action on $R(D)$,
 \[
  K(I,R)\simeq (V/W)/G,
 \]
 where the action on $V/W$ is induced by the original affine action.
\end{enumerate}
\end{theorem}
\begin{proof}
\textit{Item~1.} The condition exactly ensures that the induced map is well defined; the inverse element of the group ensures its invertibility.

\textit{Item~2.} Equality of output orbits means the existence of $g$ with $R(d')=R(gd)$, that is, the chain $d\sim_I gd\sim_R d'$. Conversely, both relations preserve the output orbit.

\textit{Item~3.} The common factor is constant under the action of $G$ and under translations by vectors of $N$. Conjugating a translation by $n$ with the action of $g$ gives a translation by $L_gn$. All such translations generate the translations by vectors of $W$, which is invariant under all $L_g$. Hence the common function factors through $V/W$ and is invariant under the induced action. The converse statement follows from $N\subseteq W$. The equality of the complete algebras of functions establishes the equality of the relations.
\end{proof}

For a finite-dimensional complete space, the saturation of the kernel can be constructed by successive closure under the linear parts of the generating transformations and their inverses: each strict enlargement raises the dimension until an invariant space is obtained. On a bounded domain that is not closed under intermediate translations, the last formula of the theorem is not required; the actual pairs of admissible labels must be used. For an irreducible linear action and $N\ne0$ we have $W=V$. If, however, the reading itself identifies exactly the orbits of another action $H$, the common factor equals $D/\langle G,H\rangle$, since chains of two orbit relations correspond to words of the generated group.

Theorem~\ref{p03b:b2-3} describes the common factor as a whole. For separate linear and quadratic functions, accessibility through an affine reading is verified by an explicit algebraic criterion.

\begin{lemma}[Accessibility of linear and quadratic functions]\label{p03b:l-quadratic}
Let an affine reading $R(x)=Ax+c$ be given on a complete linear type, let the group $G$ act affinely, $g(x)=L_gx+b_g$, and let $W$ be the saturation of the kernel from Theorem~\ref{p03b:b2-3}.
\begin{enumerate}
 \item A functional $\lambda x$ is accessible through $R$ if and only if $\lambda$ annihilates $\ker A$.
 \item For an already invariant functional this is equivalent to annihilating $W$.
 \item A quadratic function $x^\top Mx+b^\top x+d$, where $M=M^\top$, is accessible through $R$ if and only if
 \[
  \ker A\subseteq\ker M,\qquad b\in\operatorname{row}A.
 \]
 \item Equivalently, $M=A^\top H A$, $b=A^\top t$ for some symmetric form $H$ and some $t$.
 \item For an invariant function in Item~3 one can replace $\ker A$ by $W$.
 \item A quadratic function is invariant under the affine action if and only if for all $g\in G$
 \[
  L_g^\top M L_g=M,\quad
  L_g^\top(2Mb_g+b)=b,\quad
  b_g^\top Mb_g+b^\top b_g=0.
 \]
\end{enumerate}
\end{lemma}
\begin{proof}
\textit{Items~1 and~3.} On a complete linear type the fibers of the reading are the translates $x+\ker A$, so a function is accessible through $R$ exactly when its difference along all $n\in\ker A$ is zero. For a functional this difference equals $\lambda n$. For a quadratic function the criterion is obtained by setting to zero the difference
\[
 2x^\top Mn+n^\top Mn+b^\top n=0.
\]
Equality for all $x$ gives $Mn=0$, after which $b^\top n=0$ remains.

\textit{Item~4.} For a symmetric $M$ the inclusion $\ker A\subseteq\ker M$ is equivalent to the representation $M=A^\top H A$, and the condition $b\in\operatorname{row}A$ to the representation $b=A^\top t$.

\textit{Items~2 and~5.} An invariant function lies in $\mathcal A(I)$. By Theorems~\ref{p03b:b1-1} and~\ref{p03b:b2-3} it is accessible through $R$ if and only if it is constant along translations by vectors of $W$. The argument of Items~1 and~3 with $W$ in place of $\ker A$ gives the required statement.

\textit{Item~6.} The invariance conditions are obtained directly by substituting $g(x)$ into the quadratic function and comparing the quadratic, linear, and constant terms.
\end{proof}

\begin{remark}
The complete original Gram matrix, including the diagonals, on a free table whose columns independently take any values of the complete space, is accessible only if the reading is injective on the corresponding joint space. Indeed, a nonzero invisible variation of a free column, that is, its nonzero change along the kernel of the reading, changes its norm.
\end{remark}

\subsubsection{Equality Relations of Results of Computational Operators}

First the forms of eight classes of operations are specified (Definition~\ref{p03b:d-operator-contracts}). Then Proposition~\ref{p03b:b2-4} computes for each class the equality relation of results, Theorem~\ref{p03b:b2-5} derives from it a classification of accessible invariant functions, and Remark~\ref{p03b:b2-6} names its limits. The subsection concludes with a summary matrix of conditional specializations (Tables~\ref{pci:tab:operator-matrix-1} and~\ref{pci:tab:operator-matrix-2}).

Theorem~\ref{p03b:b1-1} defines the common factor once the equality relation of actual results has been established. To compute this relation, the properties of the operator itself must be taken into account: the form of the operator determines which distinctions of the input are lost in its result. Below we introduce eight contracts (Definition~\ref{p03b:d-contract}), each of which specifies the form of one class of operations. They specify mathematical classes of operations, and not mandatory realizations of every transformer.

\begin{definition}[Eight operator contracts]\label{p03b:d-operator-contracts}
A change of an argument of an operator is called \emph{invisible} if it does not change the observed result; the linear space of invisible changes is called the \emph{invisible space}. Denote by $X$ the matrix of coordinate functions of an object on labeled probes: its rows are the coordinates of the object as functions of the probe. The \emph{operator contracts} are the following eight classes of operations.
\begin{enumerate}
 \item[A.] \emph{Affine reading}: a map $x\mapsto Ax+b$ with a matrix $A$ and a shift~$b$.
 \item[P.] \emph{Positional and mask contract}: an actual linear map with blocks $A_{ij}$ that are zero outside the permitted causal domain; the block $A_{ij}$ carries the component of position~$j$ to the component of position~$i$. A special case is \emph{scalar mixing} $A=C\otimes\operatorname{id}_E$, where $C=(C_{ij})$ is a matrix of scalar coefficients and $E$ is the space of the component of one position. The \emph{positional flag} is the increasing sequence of spaces of functions of the first $p$ positions, $p=1,2,\ldots$ (the spaces $L_p$ of Definition~\ref{p03a:d3}).
 \item[N.] \emph{Normalization}: an actual map of the form $N=\nu\circ P$, where $P$ is a linear or affine centering and $\nu$ is a normalizing map. A normalization is called \emph{radial} if $\nu(v)=a(\|v\|)v$ with a positive function~$a$; a special case is $\nu(v)=v/\|v\|$ on nonzero vectors. Denote by $S$ the joint space of admissible shifts of the argument of the normalization.
 \item[F.] \emph{Local nonlinear transformation}: the map
 \[
  F(x)=A_{\mathrm{out}}\varphi(A_{\mathrm{in}}x+b_{\mathrm{in}})
       +b_{\mathrm{out}},
 \]
 where $A_{\mathrm{in}},b_{\mathrm{in}}$ is the input affine map, $\varphi$ is a pointwise nonlinearity, and $A_{\mathrm{out}},b_{\mathrm{out}}$ is the output affine map.
 \item[B.] \emph{Multi-argument computation}: a bilinear map $B$ of two arguments $u$ and~$v$, as well as \emph{routing}: the application of a map $F_b$ chosen by an actually computed \emph{routing label}~$b$.
 \item[H.] \emph{Normalized aggregation}: for each actual row~$c$ of the aggregation and each head~$h$ a nonempty admissible mask and positive weights $w_{hj}$ on it are given, and
 \[
  D_h=\sum_j w_{hj},\qquad
  N_h=\sum_j w_{hj}v_{hj}.
 \]
 Under affine merging of heads the actual observation equals
 \[
  R_c=b_c+\sum_h O_{ch}\frac{N_h}{D_h}.
 \]
 Here
 \begin{itemize}
  \item $v_{hj}$ are the transmitted vectors;
  \item $D_h>0$ is the \emph{normalizing denominator};
  \item $N_h$ is the \emph{unnormalized numerator};
  \item $O_{ch}$ are fixed output maps, and $b_c$ is a shift;
  \item $a_j=w_j/\sum_iw_i$ are the normalized weights of one head for a fixed mask.
 \end{itemize}
 The aggregation satisfies the \emph{log-linear contract} if
 \[
  \log w_j=c_0\langle q,k_j\rangle+b_j,\qquad c_0\ne0,
 \]
 where $q$ is the query, $k_j$ is the key of position~$j$, and $c_0,b_j$ and the positional maps are fixed.
 \item[S.] \emph{Addition, residual connections, and concatenation}: the sum of two arguments $u+v$, the residual transformation $x+H(x)$, and the concatenation $(u,v)$. Denote by $\operatorname{Lip}H$ the Lipschitz constant of the map $H$ on the pairs under consideration.
 \item[C.] \emph{Composition and complete live boundaries}: the composition $F\circ X$ of a subsequent map~$F$ with a preceding map~$X$, in particular the passage between successive complete live boundaries (Definition~\ref{ltint:p00:boundary}), each of which is determined by the previous one. Denote by $E_{\mathrm{prev}},\mathcal A_{\mathrm{prev}}$ and $E_{\mathrm{next}},\mathcal A_{\mathrm{next}}$ the equality relations and the factor algebras of the previous and the next boundaries.
\end{enumerate}
\end{definition}

\begin{example}
In standard attention with softmax the weight of position~$j$ in one head is $w_j=\exp(\langle q,k_j\rangle/\sqrt{d_k})$, where $d_k$ is the dimension of the key. This is a special case of normalized aggregation satisfying the log-linear contract with $c_0=1/\sqrt{d_k}$ and $b_j=0$. An additive positional bias of the logarithm of the weight gives nonzero~$b_j$.
\end{example}

The following proposition gives, for each contract, a necessary and sufficient condition for the equality of the observed results, that is, it computes the equality relation of the actual observation.

\begin{proposition}[Operator criteria of equality]\label{p03b:b2-4}
Let $x,x'$ be two admissible objects of the same type, and $\Delta x=x-x'$ wherever subtraction is defined. For each of the contracts of Definition~\ref{p03b:d-operator-contracts}, the necessary and sufficient condition for the equality of the observed results has the form stated below. When a whole labeled table is observed, the condition must hold on all its actual ports and labels.
\begin{enumerate}
 \item[A.] Affine reading.
 \begin{enumerate}
  \item For a map $x\mapsto Ax+b$ equality of results is equivalent to
  \[
   \Delta x\in\ker A.
  \]
  \item For the matrix $X$ of coordinate functions on labeled probes, the output linear span for $b=0$ has the form $\operatorname{row}(AX)\subseteq\operatorname{row}X$.
  \item The loss of its dimension equals $\operatorname{rank}X-\operatorname{rank}(AX)$.
  \item In the affine case, spans containing the constant function are used, and the loss equals
  \[
   \operatorname{rank}\begin{bmatrix}1\\X\end{bmatrix}
   -\operatorname{rank}\begin{bmatrix}1\\AX\end{bmatrix}.
  \]
 \end{enumerate}
 \item[P.] Positional and mask contract.
 \begin{enumerate}
  \item For a map with blocks $A_{ij}$ that are zero outside the permitted causal domain, equality of results is equivalent to
  \[
   \sum_j A_{ij}\Delta x_j=0
   \quad\text{for each observed }i.
  \]
  \item For scalar mixing $A=C\otimes\operatorname{id}_E$ we have $\ker A=(\ker C)\otimes E$.
  \item For a lower triangular square matrix $C$, mixing is invertible on the whole positional flag if and only if the diagonal entries of $C$ are nonzero.
  \item On a bounded attained set, distinguishability may be preserved even by a noninvertible map.
  \item For vector-valued functions $x_j$ on labels the transformed prefix class equals
  \[
   \operatorname{span}\left\{\sum_j C_{ij}x_j:i\leq p\right\}.
  \]
  \item The rank loss equals the dimension of the original span minus the dimension of the output span.
  \item In the general block case the linear and affine criteria are applied for each prefix.
 \end{enumerate}
 \item[N.] Normalization $N=\nu\circ P$.
 \begin{enumerate}
  \item Equality of results is determined first by the fibers of $P$ and then by the fibers of $\nu$ on the attained image.
  \item If $\nu$ is injective on the attained image, exactly the equality relation of $P$ is preserved.
  \item For $\nu(v)=v/\|v\|$ on nonzero vectors the fibers are positive rays.
  \item More generally, if $\nu(v)=a(\|v\|)v$ and $a>0$, two nonzero vectors have the same result if and only if their directions coincide and the values $ra(r)$ coincide, where $r$ is the length of the vector.
  \item For a joint space of admissible shifts $S$, the accessible linear invariants before the application of $\nu$ have the form $S^\perp\cap\operatorname{row}P$, where $\operatorname{row}P$ refers to the linear part of the map.
 \end{enumerate}
 The zero vector is considered separately if the map is defined at zero. After the application of $\nu$ its own fibers must be taken into account.
 \item[F.] Local nonlinear transformation.
 \begin{enumerate}
  \item The exact criterion of equality is
  \[
   \varphi(A_{\mathrm{in}}x+b_{\mathrm{in}})
   -\varphi(A_{\mathrm{in}}x'+b_{\mathrm{in}})
   \in\ker A_{\mathrm{out}}.
  \]
  \item If $\varphi$ and $A_{\mathrm{out}}$ are injective on the corresponding attained images, then $E_F=E_{A_{\mathrm{in}}}$.
  \item For an arbitrary nonlinearity the output affine span need not be a subspace of the input one.
  \item The complete algebra of output functions is contained in the input one.
 \end{enumerate}
 \item[B.] Multi-argument computation.
 \begin{enumerate}
  \item For a bilinear map $B$ the equality $B(u,v)=B(u',v')$ is equivalent to
  \[
   B(\Delta u,v)+B(u',\Delta v)=0.
  \]
  \item For fixed $v$ this is a linear criterion in $u$.
  \item When both arguments change, there is a unique linear map $T$ on the tensor product such that $B(u,v)=T(u\otimes v)$.
  \item Hence the condition has the form $T(u\otimes v-u'\otimes v')=0$.
  \item For an independent complete variation of $u$ and a fixed catalog of arguments $v$, the joint invisible space equals the intersection of $\ker B(\cdot,v)$.
  \item For routing with an actually computed label $b$ and a map $F_b$, the condition is $F_b(x)=F_{b'}(x')$, even when $b\ne b'$.
 \end{enumerate}
 The condition of Item~(d) is applied to the attained set of simple tensors, not to the whole free tensor space. If the routing label itself is exported, it should be included in the observation.
 \item[H.] Normalized aggregation.
 \begin{enumerate}
  \item Equality of observations on two admissible probes $x,x'$ is equivalent to the following identity for each $c$:
  \begin{equation}\label{p03b:eq-attention}
   \sum_h O_{ch}
   \big(N_h(x)D_h(x')-N_h(x')D_h(x)\big)
   \prod_{g\ne h}D_g(x)D_g(x')=0.
  \end{equation}
  \item For a different merging map of heads, equality of its actual values is applied.
  \item For a fixed mask the normalized weights $a_j=w_j/\sum_iw_i$ coincide if and only if all $\log(w_j/w_{j_0})$ coincide relative to a chosen reference position $j_0$.
  \item Under the log-linear contract and a fixed query $q$ the invisible changes of the keys satisfy
  \[
   \langle q,\Delta k_j-\Delta k_{j_0}\rangle=0.
  \]
  \item For a catalog of queries $Q$ the key differences must be orthogonal to $\operatorname{span}Q$.
  \item When keys and queries change simultaneously, one must compare the actual logarithms of ratios, and not independent linear kernels.
  \item For fixed values $v_j$ changes of the normalized weights preserve the aggregate if and only if $\sum_j\Delta a_j=0$ and $T\Delta a=0$, where $T$ is the actual aggregation map, including the output projection if it is the one that is observed.
  \item For fixed weights the exact criterion on the values is the kernel of the joint block map with columns $a_{hj}O_{ch}$ and summation of coinciding physical slots.
  \item When weights and values change simultaneously,
  \[
   \Delta\left(\sum_j a_j v_j\right)
   =\sum_j\big(\Delta a_j\,v_j+a'_j\Delta v_j\big).
  \]
  \item If both parts are expanded relative to the old values, a mixed term $\sum_j\Delta a_j\Delta v_j$ appears, and it cannot be discarded in the final comparison.
 \end{enumerate}
 Independence of the heads is not assumed. Without the log-linear contract the linear criterion of Item~(d) is not applicable.
 \item[S.] Addition, residual connections, and concatenation.
 \begin{enumerate}
  \item For a sum, a residual transformation $x+H(x)$, and a concatenation the conditions have, respectively, the form
  \[
   \Delta u+\Delta v=0,\qquad
   \Delta x+H(x)-H(x')=0,\qquad
   \Delta u=\Delta v=0.
  \]
  \item On the free product the kernel of addition consists of pairs $(h,-h)$.
  \item For one fixed summand the other is not lost.
  \item A residual connection is injective on $D$ if for no distinct admissible pair $H(x)-H(x')=-\Delta x$.
  \item It suffices that $\operatorname{Lip}H<1$ on the pairs under consideration: then
  \[
   \|\Delta x+H(x)-H(x')\|
   \geq(1-\operatorname{Lip}H)\|\Delta x\|.
  \]
  \item The presence of an identity bypass by itself does not guarantee injectivity of the sum.
  \item Concatenation gives the common refinement of the equality relations (Definition~\ref{p03b:d-lattice}).
 \end{enumerate}
 \item[C.] Composition and complete live boundaries.
 \begin{enumerate}
  \item For a composition $F\circ X$ the equality relation is the preimage of the relation $E_F$ under $X$.
  \item For successive complete live boundaries, each of which is determined by the previous one, the following inclusions hold:
  \[
   E_{\mathrm{prev}}\subseteq E_{\mathrm{next}},\qquad
   \mathcal A_{\mathrm{next}}\subseteq\mathcal A_{\mathrm{prev}}.
  \]
  \item Several jointly observed outputs give the intersection of the equality relations.
  \item If the output map of logits is the positive normalized exponential distribution (softmax, Definition~\ref{ltint:p00:src:a07:def:softmax}), equality of distributions is equivalent to the difference of the logits lying in $\operatorname{span}\{1\}$.
 \end{enumerate}
 For another output map, its own equality relation is checked.
\end{enumerate}
\end{proposition}
\begin{proof}
\textit{General property of composition.} Item~C(a) follows from the definition of the preimage of a relation. An injective map on the attained intermediate image does not merge additional classes; Items~N(b) and~F(b) follow.

\textit{Contracts A, P, B, and S.} The affine, block, bilinear, and additive criteria are obtained by subtracting two actual results. The equality of the kernel of tensor positional mixing is verified in the basis of $E$.

\textit{Contract N.} The formula for radial normalization follows from comparing direction and length.

\textit{Contract H.} Multiply the difference of the results by the positive product $\prod_h D_h(x)D_h(x')$. We obtain exactly \eqref{p03b:eq-attention}, and positivity ensures the reverse passage. Equality of the normalized weights is equivalent to equality of their ratios to the reference weight. Under the log-linear contract, subtracting logarithms cancels the fixed terms and gives the stated scalar conditions. For fixed values or weights the corresponding map is linear; under a joint change the subtraction gives the stated bilinear formula.

\textit{Contract C.} For a complete live boundary the next map is determined by the previous live arguments, which gives the inclusion of relations of Item~C(b).

Thus none of the formulas requires an extension of the set of admissible pairs to the whole space, unless such an extension is part of the contract.
\end{proof}

For Contract B a related technique is known. For polynomial networks, Nissen Gonzalez et al. \cite[Section~2.3, Appendix~A.1, Formulas~(6)--(9)]{p03b-nissen2026} use polarization: on a complete common real input the symmetrized tensor uniquely determines the polynomial, and local symmetrization in a deep network takes into account the permutations compatible with the decomposition tree. This is a special case of the analysis of functional equivalence. Here a fixed operator on actually admissible tuples is considered, and not the equivalence of parametrizations of a polynomial architecture.

For Contract H with complete unmasked single-head attention, Santos-Escriche et al. \cite[Lemma~1, Formula~(5), Appendix~D.1]{g10-santos2026} obtain a particular criterion of invariance of the normalized weights under an orthogonal transformation of the input. Equality of these weights does not replace the equality of the whole observation~\eqref{p03b:eq-attention} when the transmitted vectors and the merging maps change.

The condition of Item~H(g) on the normalized weights for a fixed matrix of values is known: Brunner et al. \cite[Sections~3.2--3.4, Formulas~(4)--(9)]{p03-brunner2020} characterize invisible changes through the left kernel of the transfer matrix and separately take into account the row normalization condition. Here the same linear criterion is included in the general system of actual operator contracts. It does not mean that every admissible perturbation of the weights is realized by a change of queries and keys of a fixed transformer.

The contraction condition and the lower bound of Item~S(e) are known for invertible residual networks: Behrmann et al. \cite[Theorem~1, Lemma~2; Appendix~A]{p03-behrmann2019}. Here only injectivity on the declared domain of admissible pairs is used; the existence of an inverse map on the whole ambient space is not required.

Proposition~\ref{p03b:b2-4} computes the equality relation of the actual observation for each contract. Together with Theorems~\ref{p03b:b1-1} and~\ref{p03b:b1-2} this gives a classification of the functions that are invariant with respect to the complete classifier~$I$ in the sense of Definition~\ref{p03b:d-carrier} and are accessible through the actual observation~$R$.

\begin{theorem}[Classification of accessible invariant structures]\label{p03b:b2-5}
Let $I$ be a complete classifier of one of the twelve families of invariants of Chapter~\ref{p03a:chapter} (Section~\ref{p03a:catalog}, Table~\ref{pci:tab:invariant-families}), and let $R$ be an actual observation of an operator to which a contract of Proposition~\ref{p03b:b2-4} applies.
\begin{enumerate}
 \item All invariant functions on the declared domain that are accessible through $R$ constitute $\mathcal A(I)\cap\mathcal A(R)$.
 \item For a given class of candidates the selection is performed by Theorem~\ref{p03b:b1-2}.
\end{enumerate}
The substantive laws for the families, including orbital, prefix, relative, differential, and topological structures, are given in Appendix~\ref{p03b:operator-matrix}.
\end{theorem}
\begin{proof}
For each contract, Proposition~\ref{p03b:b2-4} computes exactly the equality relation of the declared result. The classifier $I$ is taken only on the proved domain of completeness of the corresponding family. The common factor and the bounded class are determined by Theorems~\ref{p03b:b1-1} and~\ref{p03b:b1-2}; the orbital specialization follows from Theorem~\ref{p03b:b2-3}. Applying this to the structures of each family and to their actual labelings gives the laws of Appendix~\ref{p03b:operator-matrix}. Hence no accessible function of the declared family is excluded from the computed class, and no inaccessible function is included in it.
\end{proof}

\begin{remark}[Limit of the operator classification]\label{p03b:b2-6}
The whole statement refers to a fixed instance and given admissible probes. The existence of a maximal physical group of transformations or of a universal numerical space of invariants for all parameters is not assumed. Already the zero and the injective output maps may give different common factors. Under the sole condition of determinism, an arbitrary equivalence relation on a finite domain is realized by an abstract map onto the set of classes; this does not assert that an arbitrary such map is realizable by a fixed transformer. Informational accessibility of a function does not mean that the actual operator directly computes precisely this function.
\end{remark}

To compare the conditional specializations of the classification of the twelve families under the eight actual operator contracts, we give a matrix consisting of two parts (Tables~\ref{pci:tab:operator-matrix-1} and~\ref{pci:tab:operator-matrix-2}). The columns $A,P,N,F,B,H,S,C$ refer, respectively, to the affine map, positional mixing, normalization, local nonlinearity, multi-argument computation, normalized aggregation, addition or concatenation, and composition. The symbols in the table denote the following mathematical specializations:
\begin{itemize}
\item $L$ --- linear or affine image and kernel;
\item $Q$ --- the quadratic criterion of Lemma~\ref{p03b:l-quadratic}, which supplements Theorem~\ref{p03b:b2-3};
\item $G$ --- the orbital law under an established action and compatibility;
\item $J$ --- compatibility and a single consistent transporter;
\item $P$ --- the labeled prefix flag;
\item $T$ --- the relative module;
\item $D$ --- the differential criterion;
\item $U$ --- topological or regular descent.
\end{itemize}
If the premise of a specialization is not satisfied, the exact equality test for the actual result is retained, and no conclusion is drawn about the presence of a missing structure. For a finite domain, the computable selection of Theorem~\ref{p03b:b1-2} is applied. For ease of reading, the single matrix is divided into two parts.

\begin{table}[tbp]
\centering
\caption{Part 1 of the technical matrix of operational factors: $A$ --- affine map, $P$ --- positional mixing, $N$ --- normalization, $F$ --- local nonlinearity. The codes of the types of criteria are explained immediately before the matrix; if the premises are not satisfied, the exact test of equality of outputs remains.}\label{pci:tab:operator-matrix-1}
\begin{tabular}{p{0.30\textwidth}*{4}{p{0.135\textwidth}}}
\hline
Family & A & P & N & F\\ \hline
1 channel & L,Q,G & L,Q & G,L & G,steps\\
2 scalar-positional & L,P for prefixes & P & P if pointwise & P if pointwise\\
3 block-causal & P,L & P,L & P,G & P,steps\\
4 joint channel/position & J,G,Q & J,G & J,G & J,G\\
5 whole sequence/flag transfer & P,Q,G & P,Q & G,P & G,P\\
6 cross-layer & T & T,P & T & T\\
7 normalization/shifts & L,G & L,G & G,rays & steps,G\\
8 nonlinear compensation & G,steps & G,P & G,steps & G,steps\\
9 reading interfaces & L,Q & L,P & steps & steps,L\\
10 tied\slash fixed\slash degenerations & J,L & J,L & J & J\\
11 infinitesimal/finite & D,L & D,L & D & D\\
12 topology/external factor & U,G & U,P & U,G & U\\
\hline
\end{tabular}
\end{table}

\begin{table}[tbp]
\centering
\caption{Part 2 of the technical matrix of operational factors: $B$ --- multi-argument computation, $H$ --- normalized aggregation, $S$ --- addition or concatenation, $C$ --- composition. The families and the codes of the criteria are the same as in the first part of the matrix.}\label{pci:tab:operator-matrix-2}
\begin{tabular}{p{0.30\textwidth}*{4}{p{0.135\textwidth}}}
\hline
Family & B & H & S & C\\ \hline
1 channel & tensor,Q & L,Q,G & L,Q,J & L,G\\
2 scalar-positional & P,J & P,\hspace{0pt}coefficients & P,J & P\\
3 block-causal & P,J & P,L & P,J & P\\
4 joint channel/position & J,tensor,G & J,G & J,G & J,G\\
5 whole sequence/flag transfer & J,G & P,Q & J,Q & P,G\\
6 cross-layer & T,J & T,L & T,J & T\\
7 normalization/shifts & G if joint & log-ratios,L & G,L & G\\
8 nonlinear compensation & G,J & G,J & G,J & G,U\\
9 reading interfaces & tensor,J & full H & L,J & J\\
10 tied\slash fixed\slash degenerations & J & shared slots H & J & J\\
11 infinitesimal/finite & D & D & D & D\\
12 topology/external factor & U,J & U,J & U,J & U\\
\hline
\end{tabular}
\end{table}

The distinction between preserved information and accessibility to a bounded family of continuations is also studied in \cite[Sections~5.4--5.5, Theorem~9 and Corollary~10]{p03b-freytes2026v4}.

The necessity of specifying the compatibility group explicitly and of distinguishing spaces with different actions is emphasized by Yao et al. \cite[Definitions~3.1, 3.3--3.5, Proposition~4.3]{p03b-yao2026group}. They study the equivariance of an analysis procedure and the invariance of a statement about a representation, including under composition of analysis steps. Here we additionally classify the factors of the declared actual readings and the descent conditions of the computational operations themselves; the equivariance of an external analysis procedure does not ensure this.

Tran et al.~\cite[Theorems~4.1--4.2, Appendix~F, Lemma~F.2]{p03b-tran2026attention} establish conditions for the functional equivalence of multi-head attention with positional encoding. Their conclusions about parameters rely on rank-completeness conditions and on distinguishability of the heads, and on equality of functions on the complete domain of inputs, and not on coincidence on separate probes. Here the operator contracts single out exact fibers on the declared attained domain for a fixed computation graph; the inverse recovery of parameters from these fibers is not asserted.

\subsection{Laws of Transformation of Operational Factors}\label{p03b:b3}

The existence of a common factor of a single observation does not yet define operations on a system of such factors. It must be established when an actual computational map preserves simultaneously the value of the result and the domain of its definedness. First the saturation and descent of a partial operation are introduced (Definition~\ref{p03b:d-descent}), and Theorem~\ref{p03b:b3-1} gives a criterion of descent. Then Theorem~\ref{p03b:b3-2} describes the composition of induced maps and the loss of distinctions, Theorem~\ref{p03b:b3-3} the coherence of contextual factors, and Definition~\ref{p03b:alg-context} and Proposition~\ref{p03b:alg-context-desc} the contextual factor of joint actions. After that the relations of alternative executions (Theorem~\ref{p03b:alg-rel-desc} and Proposition~\ref{p03b:alg-refinement}), the transport of measures and stochastic actions (Theorem~\ref{p03b:alg-kernel}), and the additional laws under compatible group actions (Theorems~\ref{p03b:b3-4} and~\ref{p03b:b3-6} and Proposition~\ref{p03b:b3-5}) are considered.

An actual operation of a transformer is often defined not on all combinations of inputs: for example, the assembly of several operands is admissible only if their formats are compatible. Descent of an operation to factors means that both the class of its result and its definedness depend only on the classes of the inputs. Then an operation arises on the set of classes that commutes with the actual one.

\begin{definition}[Saturation and descent of a partial operation]\label{p03b:d-descent}
Let $X_i$ be the input types (Definition~\ref{p03b:alg-joint}), $C\subseteq\prod_i X_i$ the domain of compatible tuples, and $F:C\rightharpoonup Y$ an actual partial operation with domain of definition $U\subseteq C$. Let $q_i:X_i\to S_i$ and $r:Y\to T$ be quotient maps, and $Q=(q_i)|_C$. Here
\begin{itemize}
 \item the \emph{domain of compatible tuples} is the set $C$ of tuples of inputs that may be fed to the operation simultaneously;
 \item a \emph{partial operation} $F$ is defined on a subset $U$ and is undefined at the remaining points of~$C$; this is indicated by the arrow~$\rightharpoonup$;
 \item a \emph{quotient map} is a surjective map of a type onto a set of classes, that is, an observation on this type considered together with its attained image (Definitions~\ref{p03b:d-probes} and~\ref{p03b:d-observation});
 \item $Q$ is the coordinatewise application of the input quotient maps to compatible tuples.
\end{itemize}
The set $U$ is called \emph{saturated with respect to the relation $E_Q$ relative to~$C$} if $x\in U$, $x'\in C$, and $Q(x)=Q(x')$ imply $x'\in U$.

One says that the operation $F$ \emph{descends} to the factors if on the attained set $Q(C)$ there exists a partial operation $f$ satisfying
\[
 x\in U\ \Longleftrightarrow\ Q(x)\in\operatorname{dom}f,
\]
\[
 r(F(x))=f(Q(x)),\qquad x\in U.
\]
Such an operation $f$ is called \emph{induced}. If only the second equality is required, that is, equality of the result only on~$U$, one speaks of \emph{weak descent}. If the induced operation is required to be defined on the whole declared product of quotient types, and not only on $Q(C)$, one speaks of \emph{strong correspondence}. \emph{Coverage} of the compatible tuples is the condition that every combination of classes of this product is attained by some tuple from~$C$.
\end{definition}

\begin{theorem}[Descent of a partial operation]\label{p03b:b3-1}
Let the conditions of Definition~\ref{p03b:d-descent} hold. An induced operation $f$ on the attained set $Q(C)$ exists and is unique if and only if the following two conditions hold:
\begin{enumerate}
\item $U$ is saturated with respect to the relation $E_Q$ relative to $C$;
\item if $x,x'\in U$ and $Q(x)=Q(x')$, then $r(F(x))=r(F(x'))$.
\end{enumerate}
Moreover, $\operatorname{dom}f=Q(U)$ and $\operatorname{im}f=r(F(U))$.
\end{theorem}
\begin{proof}
Necessity follows by substitution. We prove sufficiency. By the first condition, the complete preimage of $Q(U)$ in $C$ coincides with $U$. By the second condition, the value $f(s)=r(F(x))$ for a representative $Q(x)=s$ does not depend on the choice of the representative. Surjectivity onto the attained image ensures uniqueness.
\end{proof}

For weak descent, in which equality of the result is required only on $U$, the second condition is necessary and sufficient. For strong correspondence on the declared product of quotient types, coverage of the compatible tuples is additionally required: a physical result cannot be assigned arbitrarily to unattained combinations.

This criterion is related to the classical distinction between congruences and closed congruences of partial algebras; see \cite[Section~1.4, Lemmas~1.11--1.13, Proposition~1.15]{burmeister1993} and \cite[pp.~583--585]{p03b-burmeisterwojdylo1992}. Here the distinction is applied to a separately given domain of compatible tuples, and therefore we do not assume completeness of the product of input types. If the factors are given by the strong contextual congruence of Chapter~\ref{sec:p01} (Theorem~\ref{p01:t06}, Definition~\ref{p01:d08}) and all successive replacements of arguments are admissible, both conditions follow from its definition. On a bounded domain the admissibility of \emph{hybrid tuples}, that is, tuples composed of parts of different tuples, must be verified separately.

In particular, if an output signature $R$ (Definition~\ref{p03b:d-signature}) is given on the common domain $D$, it descends through the input classifier $I$ if and only if $E_I\subseteq E_R$. Preservation of all of $I$, conversely, requires $E_R\subseteq E_I$. Under both inclusions the attained factors are consistently bijective. If there is a loss, its exact information limit is given by Theorem~\ref{p03b:b1-1}.

The consistency of a compositional explanation by means of commuting maps between syntax, computational semantics, and explanation is formalized by Gauderis et al.~\cite[Definitions~2.4, 3.1, 4.1]{p03b-gauderis2026}. In that work the faithfulness of the explanation is additionally linked to the recovery of the computational semantics. Here neither a given language of explanation nor the inverse recovery of the entire semantics is assumed: the descent conditions refer to the declared factors of value and definedness of actual operations.

Palumbo et al.~\cite[Section~3, Axioms~1--4]{p03b-palumbo2024} distinguish the probabilistic agreement of separate components and prefixes of an interpretation, as well as their replaceability preserving the output of the original network. In particular, agreement of separate components with a given probability does not by itself ensure the same probability of agreement of a prefix. Below we consider the exact descent of partial operations on compatible domains; a probabilistic verification of an approximate interpretation does not replace this contract (Definition~\ref{p03b:d-contract}).

A related principle of local verifiability is formulated by Tikka~\cite[Definitions~3.1--3.2, Lemma~4.1, Theorem~4.2]{p03b-tikka2026}: the derivation of a causal functional remains valid for another causal diagram if all the applicability conditions of the steps of this derivation are preserved. This is a sufficient criterion for a fixed derivation in the probabilistic calculus; a failure of the check does not by itself prove that the functional is incorrect. Below the statement refers to the composition of actual partial operations of one declared graph, and not to the transfer of formulas of the do-calculus between causal models.

The computation of a transformer is composed of local operations connected by arrows of the graph, that is, by edges along which values of a definite type are transmitted. If every local operation descends to factors, then the whole computation descends as well. Moreover, on successive complete live boundaries (Definition~\ref{ltint:p00:boundary}) distinctions of probes can only be lost.

\begin{theorem}[Composition and loss of distinctions]\label{p03b:b3-2}
Let all local operations of a finite typed computation graph satisfy the descent conditions of Theorem~\ref{p03b:b3-1} on their compatible domains.
\begin{enumerate}
 \item The factor of the result of each admissible computation equals the composition of the induced maps.
 \item If every local operation is in strong correspondence (Definition~\ref{p03b:d-descent}) and coverage of the declared domain of the composition holds, definedness is also preserved.
\end{enumerate}
Let, in addition, $Z_t$ be successive complete live boundaries on one domain $D$, considered as observations, and $Z_{t+1}=F_t\circ Z_t$. For a fixed classifier $I$ define the maximal common factor
\[
 K_t=D/(E_I\vee E_{Z_t}).
\]
\begin{enumerate}
 \setcounter{enumi}{2}
 \item For each step there is a natural surjection $K_t\to K_{t+1}$.
 \item For each step
 \[
  \mathcal A(I)\cap\mathcal A(Z_{t+1})
  \subseteq\mathcal A(I)\cap\mathcal A(Z_t).
 \]
 \item Consistent invertible transformations of all typed arrows transport the induced maps and these relations.
\end{enumerate}
\end{theorem}
\begin{proof}
\textit{Items~1 and~2.} We proceed by induction on the topological order of the graph. For the next node its input factors are already consistent; the local commuting square gives the factor of the result. Under strong correspondence and coverage the domain of definition is preserved. One and the same argument arriving along a common arrow cannot be replaced independently in its different occurrences.

\textit{Items~3 and~4.} On complete live boundaries, equality of $Z_t$ implies equality of $Z_{t+1}$, hence $E_{Z_t}\subseteq E_{Z_{t+1}}$. Monotonicity of the joint closure of relations gives the quotient surjection, and Theorem~\ref{p03b:b1-1} (Item~1) gives the inclusion of algebras.

\textit{Item~5.} For consistent maps $C_yF=F'C_x$ we apply Proposition~\ref{p03b:b1-3} to each actual port and its labeling.
\end{proof}

The compositional consistency of local maps has a known categorical formulation: Lorenz and Tull \cite[Definition~46, Proposition~47, Formula~(47) and Appendix~A]{p03b-lorenz2026} consider component abstraction as a natural transformation between compositional models. Local commuting diagrams ensure the consistency of composite computations. Below, verification of the definedness of partial operations and of the attainability of tuples is also required, and the factors are constructed from observations of one graph.

Monotonicity of equality relations under composition is a known property of kernels of maps; in the context of computational interfaces it is formulated in \cite[Section~4.2, Theorem~5; Appendix~C]{p03b-freytes2026v4}. Lost distinctions cannot reappear along such a sequence of complete live boundaries. This conclusion does not apply to a separate port to which independent arguments are subsequently attached. Bypass branches and not yet processed variables must enter the complete live boundary. Linear and affine spans decrease only under the corresponding linear or affine contracts. Prefix consistency between lengths (Definition~\ref{ltint:p00:prefix}) also does not follow from an attention mask alone. A special example of loss of observability in a chain of single-head attention without a mask and without bypass branches is studied by Konda \cite[Theorem~2, Appendices~B.2--B.3]{p03b-konda2026normalized}: after the tokens are reduced to a common value, the subsequent effective attention estimates do not differ in the external function. There the parameters of networks are compared, whereas here the classes of admissible probes of a fixed computation graph are compared; the results on parameter identifiability of that special model are not transferred to the present general contract.

For a finite alphabet such equality of responses in all external arguments defines the known relation of functional equivalence: Appuswamy et al. \cite[Definitions~I.4--I.5 and Remark~I.6]{p03b-appuswamy2011} use its classes to estimate the information needed for network computation. An additional common context can be included in the output signature, consisting of the responses for all its values. In what follows we consider the consistency of local quotient maps and the preservation of overlaps, and not the capacity of a network.

In the problem of zero-error coding with side information, Charpenay et al. \cite[Definitions~4--5, 10, Theorems~1, 4 and Formula~(20)]{p03b-charpenay2024} use a graph of incompatible observations. For a full support of the law, its local indistinguishability classes are given by the response vectors in all compatible contexts. This is a known analogue of the signature used here; a general law of composition of local factors under overlaps does not follow from the coding result.

When a response depends on several groups of arguments, one can ask which values of the arguments of one group are indistinguishable for the response for any values of the remaining arguments and in any context. The classes of such values form the contextual factor of this group. Theorem~\ref{p03b:b3-3} establishes how the factors of disjoint groups of arguments combine into the factor of their union.

\begin{definition}[Contextual factor of a domain of arguments]\label{p03b:b3:d-context-factor}
Let $\Omega=\prod_{i\in\mathcal I}X_i$ be a complete finite product, $\mathcal C$ a common family of contexts, and $O:\Omega\times\mathcal C\to Y$ a fixed response. For $A\subseteq\mathcal I$ define $s_A(x_A)$ as the equality class of the responses
\[
 O(x_A,x_{\mathcal I\setminus A},c)
\]
for all external arguments and $c\in\mathcal C$. Let $S_A$ be the attained image of $s_A$. Here
\begin{itemize}
 \item $\mathcal I$ is a finite set of argument indices, $X_i$ is the finite set of values of the argument~$i$; the product is \emph{complete}, that is, all combinations of values are admissible;
 \item $c\in\mathcal C$ is a \emph{context}, an additional argument of the response, common to all domains;
 \item $A\subseteq\mathcal I$ is a \emph{domain} of arguments, $x_A$ are the values of the arguments in~$A$, and $x_{\mathcal I\setminus A}$ are the \emph{external arguments};
 \item $s_A$ is the \emph{contextual factor of the domain}~$A$: the values $x_A$ and $x'_A$ lie in one class if the responses at them coincide for all external arguments and all contexts;
 \item the \emph{raw values} of the arguments are the values $x_i$ themselves, as opposed to their classes.
\end{itemize}
\end{definition}

\begin{theorem}[Coherence of contextual factors]\label{p03b:b3-3}
Let the conditions of Definition~\ref{p03b:b3:d-context-factor} hold.
\begin{enumerate}
 \item For disjoint $A,B$ there is a unique map $m_{A,B}:S_A\times S_B\to S_{A\cup B}$ satisfying
 \[
  m_{A,B}(s_A(a),s_B(b))=s_{A\cup B}(a,b).
 \]
 \item For pairwise disjoint domains these maps are coherent with respect to permutations, parentheses, and the adjunction of the empty domain.
 \item For an overlapping finite cover, the factor of the union is determined by the joint local factors and the raw values on all overlaps, if these values are preserved.
 \item Local factors alone are in general insufficient.
\end{enumerate}
\end{theorem}
\begin{proof}
\textit{Item~1.} For disjoint domains we first replace $a$ by $a'$ with the same factor $s_A$, and then $b$ by $b'$ with the same $s_B$. By the completeness of the product, both replacements are admissible for any external context. Hence the resulting factor does not change. Surjectivity of the product of the original quotient maps ensures uniqueness.

\textit{Item~2.} For three disjoint domains both compositions coincide after substitution of all original arguments, and therefore coincide on the whole quotient product. Induction gives an arbitrary finite partition.

\textit{Item~3.} For overlapping domains with coinciding original raw values on the overlaps, successive replacement of a region preserves the common arguments that have already been replaced. The same contextual argument applies at each step.

\textit{Item~4} is shown by the following example.
\end{proof}

\begin{example}
The insufficiency of local factors alone is seen on three independent signs with $O(x_1,x_2,x_3)=x_1x_2x_3$. For the domains $\{1,2\}$ and $\{2,3\}$ the local factors are $x_1x_2$ and $x_2x_3$, respectively. The tuples $(+,+,+)$ and $(-,-,-)$ have the same local factors but opposite overall results.
\end{example}

On a bounded domain the statement of Theorem~\ref{p03b:b3-3} requires the admissibility of all hybrid tuples used and a common contextual family.

Before passing to additional group symmetries, we generalize descent to families of actual continuations and alternative modes of execution.

The contextual factor of Theorem~\ref{p03b:b3-3} uses all values of the external arguments. In the computation of a transformer a state is further processed only by declared actions (Definition~\ref{p03b:d-action}). Therefore it is natural to compare states by the responses of all finite chains of these actions completed by a base observation; such chains play the role of contexts in the sense of Definition~\ref{p01:d08}.

\begin{definition}[Contextual factor of joint actions]\label{p03b:alg-context}
Let $\mathscr C_i$ be a family of actual finite contexts on $X_i$, generated by previously declared actions and base observations, including the definedness check and the identity continuation with observation. For a declared partial action $F:X_i\rightharpoonup X_j$ and $C\in\mathscr C_j$ it is required that $C\circ F\in\mathscr C_i$. On a finite horizon this condition is understood with the corresponding residual typing. Denote by $Q_C(z)$ the complete response of the context, including the provided status of undefinedness. Put
\begin{equation}\label{p03b:alg-context-eq}
 z\sim_i z'\quad\Longleftrightarrow\quad
 Q_C(z)=Q_C(z')\quad\text{for all }C\in\mathscr C_i.
\end{equation}
Here
\begin{itemize}
 \item \emph{base observations} are observations on the types declared in advance;
 \item an \emph{actual finite context} $C\in\mathscr C_i$ is a finite chain of declared actions applied to a state of type~$i$ and completed by a base observation;
 \item a \emph{definedness check} is a context reporting whether an action is defined on an argument; the indicator of definedness of an action is called its \emph{domain predicate};
 \item $Q_C(z)$ is the complete response of the context $C$ on the state~$z$;
 \item $\sim_i$ is the \emph{contextual factor of joint actions} on the type~$i$.
\end{itemize}
Diagnostic actions enter the signature only when they have been included in advance among its generating actions; additional observations are included in the system of base observations. A broader system of probes may specify a finer factor.
\end{definition}

Recall that a strong congruence of a system of partial actions is an equivalence under which equivalent arguments give results that are simultaneously defined or simultaneously undefined, and defined results are equivalent (Theorem~\ref{p01:t06}).

\begin{proposition}[Strong contextual descent]\label{p03b:alg-context-desc}
Under the conditions of Definition~\ref{p03b:alg-context} the following holds.
\begin{enumerate}
 \item The relations $\sim_i$ form the largest strong congruence of the declared partial actions that preserves the base observations.
 \item On $A_i=X_i/{\sim_i}$ partial actions with preservation of definedness are induced.
 \item The factor of a composition equals the composition of the factors.
 \item For independent multi-argument inputs, the inclusion of all one-hole contexts with the remaining arguments fixed and of the domain predicate on the complete formal domain is required; for dependent roles the joint type of Definition~\ref{p03b:alg-joint} applies.
\end{enumerate}
\end{proposition}
\begin{proof}
\textit{Item~2.} Equality of the domain predicates gives simultaneous admissibility. For admissible inputs, equality of the responses of $C\circ F$ gives equality of all responses $C$ on the results. Thus Theorem~\ref{p03b:b3-1} is applicable.

\textit{Item~3.} The composition is preserved by Theorem~\ref{p03b:b3-2}.

\textit{Item~4.} In the independent multi-argument case the replacements are carried out successively, one argument at a time, preserving the domain predicate.

\textit{Item~1.} By Item~2 the relations $\sim_i$ form a strong congruence that preserves the base observations. Any strong congruence that preserves the base observations preserves them after finite continuations by induction, that is, it is contained in~\eqref{p03b:alg-context-eq}.
\end{proof}

Here the apparatus of the strong contextual congruence of Chapter~\ref{sec:p01} (Theorem~\ref{p01:t06}) is applied. For everywhere-defined algebras, the general principle of the largest congruence that preserves the distinction of a given set is formulated in~\cite[Lemma~3.1 and Remark~3.2]{ltint-alg-almeida2023}. Here it is applied to partial typed actions with explicit preservation of definedness, and a new equivalence of individual neurons is not postulated. A factor does not require physical proximity of its representatives. It also does not attest that the observed class corresponds to any independently given meaning.

\subsubsection{Relations of Alternative Executions}

In Theorem~\ref{p03b:b3-1} each action was specified by a single partial map. However, for a single declared computational purpose, different modes of execution may have different domains. Requiring saturation of the domain of each mode separately is superfluous in this case. Therefore an action is described by the relation of all its normal results (Definition~\ref{p03b:alg-relation}); Lemma~\ref{p03b:l-relcomp} gives the composition of such relations, Theorem~\ref{p03b:alg-rel-desc} gives the condition of their descent to factors, and Proposition~\ref{p03b:alg-refinement} gives a finite procedure for constructing the coarsest stable factor.

A single action may be executed in several ways, for example by different components of the computation with different domains of definition. All pairs ``input--normal result'' that these modes give are collected into one relation.

\begin{definition}[Relation of actual executions]\label{p03b:alg-relation}
Suppose that for an action $a:i\to j$ a family of actual partial maps $F_{a,k}:X_i\rightharpoonup X_j$ has been established in advance. Define the relation of normal results
\begin{equation}\label{p03b:alg-relation-def}
 \mathcal R_a=\bigcup_k\{(z,F_{a,k}(z)):z\in\operatorname{dom}F_{a,k}\}.
\end{equation}
Here
\begin{itemize}
 \item $a:i\to j$ is a declared action from type $i$ to type~$j$;
 \item $F_{a,k}$ are the actual partial maps, that is, the modes of execution of the action $a$ with indices~$k$;
 \item a \emph{normal result} is the result of a defined call of one of the modes of execution;
 \item $\mathcal R_a\subseteq X_i\times X_j$ is the \emph{relation of normal results} of the action~$a$.
\end{itemize}
Two jointly acting components of the computation are described by their actual aggregate result, and not by two arbitrarily connected transitions. For a partial execution, the \emph{provided undefinedness}~$\bot$, the \emph{erroneous failure}~$\dagger$, and the \emph{unchecked outcome} are fixed separately; an empty relation of normal results by itself does not distinguish these cases.
\end{definition}

Relations of executions are composed in the same way as maps: the intermediate state must be a result of the first execution and an input of the second.

\begin{lemma}[Composition of relations]\label{p03b:l-relcomp}
Let for relations $\mathcal R\subseteq X\times Y$ and $\mathcal S\subseteq Y\times Z$ the composition be given by the formula
\begin{equation}\label{p03b:alg-relcomp}
 (x,z)\in\mathcal S\circ\mathcal R
 \quad\Longleftrightarrow\quad
 \exists y\in Y:\ (x,y)\in\mathcal R,\ (y,z)\in\mathcal S.
\end{equation}
\begin{enumerate}
 \item The composition is associative.
 \item The diagonal relation is the identity.
\end{enumerate}
\end{lemma}
\begin{proof}
\textit{Item~1.} Both triple compositions assert the existence of two equally consistent intermediate states.

\textit{Item~2.} In formula~\eqref{p03b:alg-relcomp} with the diagonal relation the intermediate state coincides with the initial or with the final one, so the composition equals the other relation.
\end{proof}

The domains and the subsequent admissibility must be determined by the actual data of the type. The statement does not extend the catalog to arbitrary physical interventions.

If states of one class have normal results in different classes, then on the factor the action does not define a single-valued operation. The following theorem gives the exact condition under which the relation of executions descends to factors into a partial operation.

\begin{theorem}[Descent of a relation and lifting of an actual composition]\label{p03b:alg-rel-desc}
Let $\pi_i:X_i\to A_i$ and $\pi_j:X_j\to A_j$ be surjective quotient maps. For the relation $\mathcal R_a$ denote
\[
 T_a(z)=\{\pi_j(y):(z,y)\in\mathcal R_a\}.
\]
Here $T_a(z)$ is the set of classes of normal results of the state~$z$. A partial operation $\bar F_a:A_i\rightharpoonup A_j$ \emph{preserves a normal result} $(z,y)\in\mathcal R_a$ if $\bar F_a(\pi_i(z))=\pi_j(y)$, and \emph{admits lifting} from a representative $z$ of a defined class if $z$ has a normal result in the class $\bar F_a(\pi_i(z))$.
\begin{enumerate}
 \item A unique partial operation $\bar F_a:A_i\rightharpoonup A_j$ that preserves each normal result and admits lifting from each representative of its defined class exists if and only if
 \begin{equation}\label{p03b:alg-B2}
  \pi_i(z)=\pi_i(z')\ \Longrightarrow\ T_a(z)=T_a(z'),
  \qquad |T_a(z)|\leq1.
 \end{equation}
 \item When these conditions hold for each generating relation, every type-consistent finite composition is preserved on the factor.
 \item If a composition is defined, it lifts to a chain of actual states from any representative of the original class.
 \item Each attained admissible intermediate result of such a chain can be used at the next step.
\end{enumerate}
\end{theorem}

The proof is given in Appendix~\ref{p03b:alg-rel-proof}. The general principle of factorization of a transition system with respect to a stable equivalence is known, in particular, from~\cite[Propositions~5.7--5.8]{ltint-alg-rutten2000}. The single-class condition on the result and the verification of the outcomes of all declared admissible calls are needed here for a partial single-valued operation. Condition~\eqref{p03b:alg-B2} itself refers to normal results. To certify a defined row of the table of the operation, that is, a set of classes of arguments on which the operation is defined, one must also exclude failure of every admissible call, and for an undefined row verify the provided status. It is not required that the same mode of execution be available on all representatives of the class.

On a finite catalog of states the factor to which all relations of executions descend can be constructed by successive refinement. The initial partition distinguishes states by base observations and statuses; at each step states are distinguished whose normal results fall into different sets of classes.

\begin{definition}[Refinement step and stable system of equivalences]\label{p03b:b3:d-refinement}
Let a finite catalog of states be closed under all declared normal transitions, with their statuses accounted for separately. Begin with the equivalences $E_i^0$ by base observations and statuses. A \emph{refinement step} is the passage from a system $(E_i^n)$ to the system $(E_i^{n+1})$ given by the condition
\begin{equation}\label{p03b:alg-B3}
 zE_i^{n+1}z'\ \Longleftrightarrow\
 zE_i^n z'\quad\text{and}\quad
 \{[y]_{E_j^n}:z\mathcal R_a y\}
 =\{[y']_{E_j^n}:z'\mathcal R_a y'\}
\end{equation}
for each declared $a:i\to j$. Here $[y]_{E_j^n}$ is the class of the state~$y$ with respect to $E_j^n$. A system of equivalences contained in $(E_i^0)$ is called \emph{stable} if the refinement step does not change it.
\end{definition}

\begin{proposition}[Finite stable refinement]\label{p03b:alg-refinement}
Let $N$ be the total number of states of all types, and let $N_0$ be the number of initial classes.
\begin{enumerate}
 \item At most $N-N_0$ strict refinements yield a stable system.
 \item It is the coarsest stable equivalence that preserves the base observations.
\end{enumerate}
\end{proposition}

The proof is given in Appendix~\ref{p03b:alg-refine-proof}. This is a finite refinement of partitions; the problem of the coarsest stable partition is studied, in particular, in~\cite{ltint-alg-paige1987}. Here no complexity estimate of their algorithm is asserted, and the physical admissibility of unknown transitions is not established. In particular, the absence of data must not be included in the initial status as a proven absence of execution.

\subsubsection{Transport of Measures and Stochastic Actions}

For a finite autoregressive protocol the original joint measure is determined by Theorem~\ref{ltint:p00:f14}. Here we consider the additional condition of its descent to the operational factor; it is not assumed that this condition holds automatically. Lemma~\ref{p03b:l-pushforward} describes the transport of measures by a deterministic operation, and Theorem~\ref{p03b:alg-kernel} the descent of a stochastic action.

A law given on a physical catalog by a choice of inputs or donors, that is, of states from which the substituted values are taken, is not a probability of a hidden meaning. If an operation descends to factors, the distribution of inputs can be transported in two ways: first by the operation and then by the output quotient map, or first by the input quotient map and then by the induced operation. The following lemma asserts that both ways give the same measure.

\begin{lemma}[Transport of measures]\label{p03b:l-pushforward}
Let a measurable partial action $F$ be consistent with the quotient maps $\pi_i,\pi_j$ and the induced operation $f$. Then for any input measure $\nu$ on the consistent domain
\[
 (\pi_j)_*F_*\nu=f_*(\pi_i)_*\nu.
\]
Here $F_*\nu$ denotes the image of the measure $\nu$ under the map~$F$, and likewise for the other maps.
\end{lemma}
\begin{proof}
The masses of one and the same measurable event are determined by the same preimages. For partial actions, consistency of definedness also ensures that the mass of the corresponding status coincides. In the finite case this is summation of masses over fibers.
\end{proof}

A deterministic action on a probabilistic object should not be identified with a random choice of one of its alternatives.

If the contract of an action itself contains randomness, the action is given by a stochastic kernel (Definition~\ref{ltint:p00:src:a07:def:kernel}): for each input a distribution of the result is specified. Descent of such an action means that the distribution of the class of the result depends only on the class of the input.

\begin{theorem}[Descent of a finite stochastic kernel]\label{p03b:alg-kernel}
Let the contract of the action contain randomness, let $K_a(z,y)$ be the actual stochastic kernel on finite joint types, and let $k_a(s,t)$ be the kernel on the corresponding quotient types. Here $K_a(z,y)$ is the probability of the result~$y$ at the input~$z$; the distribution $K_a(z,\cdot)$ is called the \emph{row} of the kernel.
\begin{enumerate}
 \item Transport of measures commutes with the quotient maps for all input measures if and only if the following condition holds:
 \begin{equation}\label{p03b:alg-C1}
  \sum_{y:\pi_j(y)=t}K_a(z,y)=k_a(\pi_i(z),t)
  \quad\text{for all }z,t.
 \end{equation}
 \item Condition~\eqref{p03b:alg-C1} is preserved under type-consistent composition.
 \item Let, instead of exact equality for each attained row, it be established that
 \begin{equation}\label{p03b:alg-C2}
  \operatorname{TV}\big((\pi_j)_*K_a(z,\cdot),
                  k_a(\pi_i(z),\cdot)\big)\leq\varepsilon_a,
 \end{equation}
 where $\operatorname{TV}$ is the total variation distance. Then for a coinciding initial law the total variation distance after $n$ actions does not exceed $\min(1,\sum_{a=1}^n\varepsilon_a)$.
 \item For a nonzero initial discrepancy, the initial total variation distance is added to the sum with the same truncation.
 \item Instead of a uniform $\varepsilon_a$ one can use the mean error with respect to the actual input measure at the given step.
\end{enumerate}
For the joint law of the history, its essential data must be preserved in the type of the state.
\end{theorem}

The proof is given in Appendix~\ref{p03b:alg-kernel-proof}. Condition~\eqref{p03b:alg-C1} is a typed version of strong lumpability of stochastic chains~\cite[Sect.~3.4, Theorem~3.4]{ltint-alg-wolfer2024}; here neither stationarity of the chain nor a random choice of the physical components of the computation of a fixed network is assumed. If the probabilities of choosing among the admissible kernels are unknown, each of them must be checked, or the statement must be restricted to an established selection policy. If necessary, the provided undefinedness and the erroneous failure are included in different states.

\subsubsection{Stabilizers and Equivariant Operations}

Orbits, stabilizers, and neutral directions are understood in the sense of Definition~\ref{ltint:p00:f07}, Definition~\ref{ltint:p00:src:a08:def:orbit}, and Theorem~\ref{ltint:p00:src:a08:thm:neutral}; below we establish laws for accessible joint operations. First the homogeneous diagram and the equivariant table are introduced (Definition~\ref{p03b:d-homogeneous}), and Theorem~\ref{p03b:b3-4} gives the stabilizer law. Then Proposition~\ref{p03b:b3-5} gives a criterion of sufficiency of evaluation of the relative module, and Definition~\ref{p03b:d-characters} and Theorem~\ref{p03b:b3-6} give the character laws for a group of signs.

The following results refine the descent law under an explicitly established group action. If the action permutes ports, a jointly labeled block of these ports is considered, and not an arbitrarily chosen separate port. Such an action is not assumed for an arbitrary transformer.

We use the classical correspondence between transitive sets and cosets of a stabilizer (for example, \cite[Theorem~3.107]{p03b-brosnan-gsets}). For a computation diagram, the joint input and its actual ports must additionally be taken into account.

If a finite group acts transitively on the probes and the computation commutes with this action, then the table of values of each message on the orbit is determined by the value at a single point, and the distinctions of this table are determined by the stabilizer of this value. Therefore the possibility of an operation is checked by comparing subgroups.

\begin{definition}[Homogeneous diagram and equivariant table]\label{p03b:d-homogeneous}
A diagram is understood in the sense of Definition~\ref{p03a:dgr}: it is a typed computation graph (Definition~\ref{p03b:d-probes}) considered together with its arrows. A \emph{message}~$e$ is a value transmitted along an arrow, and the \emph{table} of a message is its values as a function of the probe. Let $G$ be a finite group, $\Omega=G/H_0$ a homogeneous set with a left action, and $h_e:\Omega\to X_e$ an equivariant table of the actual message $e$. Denote
\[
 H_e=\operatorname{Stab}_G h_e(H_0).
\]
Here
\begin{itemize}
 \item $H_0$ is a subgroup of $G$, and $\Omega=G/H_0$ is the set of left cosets $gH_0$ on which $G$ acts by left translations; such a set is called \emph{homogeneous}, and a diagram whose probes form a homogeneous set is called a \emph{homogeneous diagram};
 \item $X_e$ is the type of the message~$e$, on which $G$ acts;
 \item the table $h_e$ is called \emph{equivariant} if it commutes with the action: $h_e(g\omega)=g\cdot h_e(\omega)$ for all $g\in G$ and $\omega\in\Omega$;
 \item $h_e(H_0)$ is the value of the table at the base point $H_0\in\Omega$;
 \item $H_e$ is the \emph{stabilizer of the message}~$e$, that is, the stabilizer of the value $h_e(H_0)$.
\end{itemize}
For an output message with base point $x_f$ its stabilizer is denoted~$H_f$.
\end{definition}

\begin{theorem}[Stabilizer law of a homogeneous diagram]\label{p03b:b3-4}
Let the conditions of Definition~\ref{p03b:d-homogeneous} hold.
\begin{enumerate}
 \item The inclusion $H_0\subseteq H_e$ holds.
 \item The image of the table is isomorphic to the homogeneous set of the stabilizer: $\operatorname{im}h_e\simeq G/H_e$.
 \item For a joint input consisting of the messages $e_1,\ldots,e_m$ the stabilizer equals $H_{\mathrm{in}}=\bigcap_i H_{e_i}$.
 \item A consistent equivariant operation with output base point $x_f$ exists and is unique on the attained joint orbit if and only if $H_{\mathrm{in}}\subseteq H_f$.
 \item The same inclusion is necessary for an actual deterministic operation of the diagram.
 \item For an independent equivariant observation with stabilizer $K$, its factor is determined through $h_e$ if and only if $H_e\subseteq K$.
 \item Equality of the factors is equivalent to equality of the stabilizers.
\end{enumerate}
\end{theorem}
\begin{proof}
\textit{Item~1.} For $h\in H_0$ we have $hH_0=H_0$, hence by equivariance $h$ preserves the value $h_e(H_0)$.

\textit{Item~2.} The map $gH_e\mapsto h_e(gH_0)$ is well defined and bijective by the definition of the stabilizer.

\textit{Item~3.} The stabilizer of a tuple equals the intersection of the stabilizers of its coordinates.

\textit{Item~4.} Equality of two representations of the input point means that the corresponding group elements differ by an element of $H_{\mathrm{in}}$. The map $g\cdot(x_i)_i\mapsto g\cdot x_f$ is well defined exactly under the inclusion $H_{\mathrm{in}}\subseteq H_f$ and is then unique.

\textit{Items~5--7} follow by the same comparison of orbit factors.
\end{proof}

For two inputs, neither is sufficient for the output if and only if $H_{e_1}\not\subseteq H_f$ and $H_{e_2}\not\subseteq H_f$. Suppose that
\[
 [G:H_{\mathrm{in}}]=[G:H_{e_1}][G:H_{e_2}].
\]
Then the joint orbit coincides with the product of the two orbits, since its embedding has the same cardinality as the product. In this case both insufficiencies mean an actual dependence of the result on each argument with the other fixed. A strict inclusion $H_{\mathrm{in}}\subsetneq H_f$ means a strict merging of joint distinctions, and not an invertible packing of the pair.

\begin{example}
Let $G=\{-1,1\}^2$ act on itself by multiplication, that is, let $H_0$ be trivial and $\Omega=G$. The message $e_1$ has the type $\{-1,1\}$ with the action $g\cdot x=g_1x$ and the table $h_{e_1}(g)=g_1$, the message $e_2$ has the same type with the action $g\cdot x=g_2x$ and the table $h_{e_2}(g)=g_2$, and the output is the base point $x_f=1$ of the type $\{-1,1\}$ with the action $g\cdot x=g_1g_2x$. Then $H_{e_1}=\{1\}\times\{-1,1\}$, $H_{e_2}=\{-1,1\}\times\{1\}$, and $H_f=\{(1,1),(-1,-1)\}$. Neither $H_{e_1}$ nor $H_{e_2}$ is contained in $H_f$, so neither input is sufficient for the output. The intersection $H_{\mathrm{in}}$ is trivial and is contained in $H_f$, so the output $g_1g_2$ is determined by the joint input; at the same time the indices are equal, $4=2\cdot2$, and the inclusion $H_{\mathrm{in}}\subsetneq H_f$ is strict.
\end{example}

Restrictions on types and stabilizers make it possible to check possible assignments over the whole graph. The absence of an assignment bypassing a required transition proves its necessity in the declared class. The existence of an assignment gives an abstract realization on orbits only under freedom in the choice of local maps. Tied parameters, extension to the ambient space, and regularity are checked separately.

Values of functions at a finite list of probes carry the space of functions to a finite-dimensional space of values. One needs to know when such evaluation does not glue relative classes together, that is, when the list of probes is sufficient.

\begin{definition}[Relative module and evaluation]\label{p03b:b3:d-module}
Let $H$ be a space of functions on fixed labels and let $D_i\subseteq W_i=D_i+V_i$ be nested families of subspaces with transitions given by inclusions. The relative module was introduced in Remark~\ref{p03a:relmodule} for denominators $U_i$, that is, the spaces of affine readings of the previous boundary; here the denominators $D_i$ are arbitrary. A \emph{relative module} is a family of relative spaces $W_i/D_i$ (Definition~\ref{p03b:d-relative}) together with the transitions between them induced by the inclusions. An \emph{evaluation map} is a linear map $E:H\to H'$; \emph{evaluation on a list of probes} $d_1,\ldots,d_m$ is the map that assigns to a function the collection of its values on these probes.
\end{definition}

\begin{proposition}[Relative module and sufficiency of evaluation]\label{p03b:b3-5}
Let the conditions of Definition~\ref{p03b:b3:d-module} hold.
\begin{enumerate}
 \item The natural transition
 \[
  W_i/D_i\ \longrightarrow\ E(W_i)/E(D_i)
 \]
 is surjective.
 \item The kernel of this transition equals
 \[
  \big((W_i\cap\ker E)+D_i\big)/D_i.
 \]
 \item All transitions are preserved, and the relative modules are isomorphic to their evaluated images if and only if $W_i\cap\ker E\subseteq D_i$ for every $i$.
 \item In finite dimension this is equivalent to preservation of the dimensions of all these modules.
 \item For a finite-dimensional space $W$ of functions there is a list of at most $\dim W$ probes on which the evaluation is injective.
\end{enumerate}
\end{proposition}
\begin{proof}
\textit{Item~1.} Surjectivity and consistency with the transitions follow from the definition.

\textit{Item~2.} The condition $E(w)\in E(D_i)$ is equivalent to the existence of $d\in D_i$ with $w-d\in\ker E$.

\textit{Items~3 and~4.} By Item~2 the transition is injective exactly when $W_i\cap\ker E\subseteq D_i$; a surjective transition of finite-dimensional spaces is injective exactly when the dimensions are equal.

\textit{Item~5.} As long as the kernel of the current evaluation is nonzero, we choose a nonzero function in it and a probe on which it takes a nonzero value. The dimension of the kernel decreases by at least one.
\end{proof}

The existence of a complete set of evaluation points for a finite-dimensional space of functions is known in interpolation theory: Martinsson, Rokhlin, and Tygert \cite[Lemma~1, p.~135]{p03b-martinsson2006} formulate the same criterion through independence of the evaluation columns. Their Theorem~2 additionally establishes a stable interpolation representation for bounded functions; here this condition and result are not used. The relative criterion above refers to the declared denominator and does not require injectivity on the whole ambient space.

Ahnouch and Elaachak \cite[Theorems~1, 3, Proposition~4]{p03b-ahnouch2026} also distinguish the number of probes from the number of independent constraints. In their Gaussian model of contrasts, under calibration of a linear reading, a probabilistic estimate of the risk on unchecked transformations is obtained, and for a connected invertible transition graph, an exact spectral estimate of the within-orbit variability through the energy on edges. These are additional quantitative results under their probabilistic and graph conditions; the relative criterion above is deterministic and concerns preservation of the declared quotient space, and not the statistical reliability of an arbitrary sample.

Evaluation must be defined on the functions under consideration, and not on arbitrarily chosen almost-everywhere representatives of classes. The existence of a list of probes does not mean that a random sample or an empirical plateau of the rank provides an exact certificate. For a nonlinear physical reading this criterion is applicable only under a separately established linear map on functions.

The orthogonality of the scalar characters of the Boolean cube and their multiplication law by symmetric difference are a classical apparatus of the analysis of Boolean functions \cite[Theorem~1.5, Facts~1.6--1.7]{p03b-odonnell2014}. Below this apparatus is applied to representations on labeled types and to separately given operator contracts.

For the group of signs $\{-1,1\}^n$ every linear representation decomposes into a sum of components on which the group acts by multiplication by the product of chosen signs. The decomposition of an equivariant table over these components shows which products of signs it carries, and the largest number of factors in such a product serves as its order.

\begin{definition}[Characters, projectors, and support of a table]\label{p03b:d-characters}
Let $G=\{-1,1\}^n$, $\Omega=G$, and let a linear representation $\rho_e$ act on each declared vector type. For an equivariant table $W_e(g)=\rho_e(g)W_e(1)$ put
\[
 \xi_I(g)=\prod_{i\in I}g_i,\qquad
 P_I=\frac{1}{|G|}\sum_{g\in G}\xi_I(g)\rho_e(g),
\]
where $I\subseteq\{1,\ldots,n\}$, and $v_{e,I}=P_IW_e(1)$. Here
\begin{itemize}
 \item $1\in G$ is the identity of the group, the collection of all ones;
 \item $I$ is an \emph{index}; it is \emph{nontrivial} if $I\ne\varnothing$; an index is identified with its indicator vector in $\mathbb F_2^n$, and the symmetric difference $I\triangle K$ corresponds to the sum of vectors;
 \item $\xi_I$ is the \emph{character} of the index~$I$;
 \item $P_I$ is the \emph{projector} of the character $I$ in the representation~$\rho_e$;
 \item $v_{e,I}$ is the \emph{coefficient} of the table $W_e$ at the character~$I$.
\end{itemize}
The \emph{character support of the table} is the set $\{I:v_{e,I}\ne0\}$, and its \emph{order} is the maximal $|I|$ in this support; the zero table has order zero. The order of a table is also called the input or output order, depending on the role of the message.
\end{definition}

\begin{theorem}[Character laws of an equivariant diagram]\label{p03b:b3-6}
Let the conditions of Definition~\ref{p03b:d-characters} hold. Then
\[
 P_IP_J=\delta_{IJ}P_I,\qquad
 \sum_I P_I=\operatorname{id},\qquad
 \rho_e(g)P_I=\xi_I(g)P_I.
\]
In particular, $W_e(g)=\sum_I\xi_I(g)v_{e,I}$, where $v_{e,I}=P_IW_e(1)$. Under a consistent change of coordinates $C$ the projectors are transported as $CP_IC^{-1}$.

Under established operator contracts (Definition~\ref{p03b:d-operator-contracts}) the following laws hold.
\begin{enumerate}
\item A fixed linear map, a sum, and a concatenation do not create new nontrivial indices. An affine map may add a constant. For an intertwiner, that is, a linear map commuting with the action of~$G$, the canonical typing is preserved, and the bias must be invariant.
\item Under an invariant pairing of queries and keys, consistent positional arguments and biases, a fixed mask, and a potential depending on invariant arguments, the weights of normalized aggregation are constant on the orbit. Hence no new nontrivial index appears under aggregation. Normalization with an invariant scalar and a consistent linear part obeys the same law.
\item Removal of selected projector components commutes with the action. If the subsequent operators are equivariant on the modified domain, the equivariance of the table is preserved. Invariant weights are again constant in $g$, but not necessarily equal to the original ones.
\item For an identical pointwise nonlinearity on channels with a permutation action of $G$, if the orbit of channels $O$ has cardinality $2^{r_O}$, each output index belongs to the linear span of the input indices over $\mathbb F_2$. It is a sum of at most $r_O$ independent indices. If the input order does not exceed $m$, the output order does not exceed $r_Om$.
\item For a bilinear map $B$ the coefficient of the output character $J$ equals
\[
 \sum_{I\triangle K=J}B(v_I,w_K),
\]
where $v_I$ and $w_K$ are the coefficients of the two input tables. Hence the output order does not exceed the sum of the input orders. For an arbitrary equivariant node, membership of the output index in the linear span of all input indices is preserved, but not necessarily the stronger estimate of Item~4.
\end{enumerate}
\end{theorem}

The proofs of the character laws and the special case of scalar intervals are given in Appendix~\ref{p03b:character-proofs}.

A nonzero component of a nontrivial character takes two opposite values, but need not be a separate physical port. None of these laws guarantees the appearance of a nonzero coefficient. In particular, the invariance of attention indices is proved only under the declared contract of invariant addressing, and not for an arbitrary model.

\subsection{Structural Interaction and the Formation of Functional Classes}\label{p03b:b4}

First, the formation module is introduced, which singles out the directions that first become accessible in a given class of functions (Definition~\ref{p03b:d-birth}, Theorem~\ref{p03b:b4-1}). Then the relative space is filtered by the order of interaction of atomic arguments (Definition~\ref{p03b:d-order}, Theorem~\ref{p03b:b4-2}), pure and mixed coordinate supports are introduced (Definition~\ref{p03b:d-pure}, Theorem~\ref{p03b:b4-3}), and the operator laws of order are established (Theorem~\ref{p03b:b4-4}). After that the functional ensemble and the measures of joint and contextual participation are defined (Definitions~\ref{p03b:alg-ensemble} and~\ref{p03b:alg-participation}, Propositions~\ref{p03b:alg-mobius} and~\ref{p03b:alg-D3}). At the end of the subsection, quadratic responses and additive separability give criteria for the identification of interactions (Theorem~\ref{p03b:b4-5}, Proposition~\ref{p03b:b4-6}).

For a finite configuration of actual interventions we use Definition~\ref{ltint:p00:f11} and the interaction formula of Theorem~\ref{ltint:p00:src:a06:thm:mobius}, when the entire corresponding Boolean cube is admissible. Relative operational classes require additional conditions of definability of the response.

On a sequence of complete live boundaries (Definition~\ref{ltint:p00:boundary}) no new complete information appears. At the same time, a nonlinear computation may form a function that was not previously accessible in a given class of readings. To describe such an effect independently of an arbitrary choice of coordinates, we first fix the relative space of functions (Definition~\ref{p03b:d-relative}), and then its structure by order of interaction.

The formation module of a node compares the functions computed by the node with the functions already computed by its ancestors and with the declared denominator. A nonzero class of this module is a direction that first appears at the node in the given class of functions.

\begin{definition}[Formation module]\label{p03b:d-birth}
Let $\mathcal H=\mathbb R^D$ be the space of functions on fixed labeled probes (Definition~\ref{p03b:d-probes}). If a broader class of functions is chosen, it is declared before the comparison. Fix a common denominator $D_0\subseteq\mathcal H$ (Definition~\ref{p03b:d-relative}), for example the constants and independently defined background functions. A node $u$ of a finite computation graph is called a \emph{strict causal ancestor} of a node~$v$ if the graph contains a directed path of positive length from $u$ to~$v$; this is written $u\prec v$. For a finite computation graph put
\[
 U_v=D_0+\sum_{u\prec v}V_u,
 \qquad
 B_v=(U_v+V_v)/U_v.
\]
Here
\begin{itemize}
 \item $V_v\subseteq\mathcal H$ is the linear span of the coordinates of the actually computed output of node~$v$, regarded as functions on the probes;
 \item $U_v$ is the \emph{ancestral hull} of node~$v$;
 \item $B_v$ is the \emph{formation module} of node~$v$, that is, the relative space with denominator~$U_v$.
\end{itemize}
The formation module $B_v$ singles out the new directions in the given class. For a local comparison, the declared previous boundary can be used in place of all ancestors; the corresponding hull is called the \emph{previous hull}.
\end{definition}

The settings with the ancestral hull and with the previous hull should not be identified.

\begin{theorem}[Formation criterion and transport of the denominator]\label{p03b:b4-1}
\begin{enumerate}
 \item A nonzero class arises in the formation module $B_v$ if and only if $V_v\not\subseteq U_v$.
 \item In finite dimension
 \[
  \dim B_v=\dim V_v-\dim(V_v\cap U_v).
 \]
 \item If all input coordinates and constant functions are included in $U_v$, and the node is affine in these arguments, then $B_v=0$.
 \item Let the coordinates change consistently: $X'_i=A_iX_i+S_i$, where the $A_i$ are invertible and the rows $S_i$ belong to the common denominator $D_0$ (or to its consistent image). Then the corresponding formation modules and their transitions coincide canonically.
\end{enumerate}
Here $X_i$ is the table of coordinates of node~$i$ on the probes, whose rows are the coordinate functions.
\end{theorem}
\begin{proof}
\textit{Items~1 and~2.} The restriction of the quotient map to $V_v$ is surjective onto $B_v$ with kernel $V_v\cap U_v$.

\textit{Item~3.} An affine computation in the stated arguments has coordinates in $U_v$.

\textit{Item~4.} For the transport of the denominator, the direct and inverse transformations give $V'_i+D_0=V_i+D_0$. Hence the ancestral sums and quotient maps are consistent.
\end{proof}

\begin{example}
On two independent signs, that is, on $D=\{-1,1\}^2$ with coordinates $u$ and~$v$, the function $uv$ does not belong to $\operatorname{span}(1,u,v)$, but is completely determined by the joint input $(u,v)$. If a node computes $uv$ from the inputs $u$ and~$v$, and the denominator consists of the constants, then its ancestral hull equals $\operatorname{span}(1,u,v)$ and the formation module is one-dimensional. Consequently, the formation of the function $uv$ in the linear class is compatible with the law of loss of complete information of Theorem~\ref{p03b:b3-2}.
\end{example}

The formation module assigns a new direction to a single node. If, however, the computation is regarded as a sequence of boundaries, new directions can be counted from all previous boundaries at once.

\begin{definition}[Accumulated hull and localization]\label{p03b:b4:d-accum}
Let $V_j$ be the hulls of coordinates on successive boundaries $j=0,1,\ldots$\,. The \emph{accumulated hull} of boundary~$t$ is the space
\[
 U_t=D_0+\sum_{j<t}V_j.
\]
The assignment of a new direction to a node by its ancestral hull is called \emph{ancestral localization}, and the assignment by the accumulated hull along a chosen order of nodes or boundaries is called \emph{cumulative localization}.
\end{definition}

For accumulated hulls the following holds
\[
 \sum_{j\leq t}\dim((U_j+V_j)/U_j)=\dim U_{t+1}-\dim D_0.
\]
This is the telescoping formula for dimensions: since $U_{j+1}=U_j+V_j$ and $U_0=D_0$, the term with index~$j$ equals $\dim U_{j+1}-\dim U_j$. The formula does not establish that the accumulated functions are physically stored. Ancestral localization does not depend on the choice of the topological order, whereas cumulative localization along an arbitrary order may depend on it. Repeated accessibility of a function at several boundaries also does not exclude recomputation.

If an admissible alignment mixes ancestral prefixes, the complete marked flag (Definition~\ref{p03a:d3}) is transported. For an arbitrary nonlinear recoding, a separate contract on the class of functions is required (Definition~\ref{p03b:d-contract}). An arbitrary enlargement of the denominator may make it equal to the whole $\mathcal H$ and destroy the relative distinction. Therefore the denominator must not be chosen according to the desired result.

A new function may depend on several atomic arguments jointly, as the product $uv$ depends on two signs. The order of interaction shows how many arguments are required simultaneously by a representative of a relative class. For this purpose the space of functions is filtered by the number of arguments used.

\begin{definition}[Filtration by order of interaction]\label{p03b:d-order}
Let $D$ be a declared subset of the product of the types of atomic arguments $X_i$, $i=1,\ldots,n$; the factors $X_i$ of this product are called \emph{atomic arguments}. For $S\subseteq\{1,\ldots,n\}$ denote by $F_S$ the space of functions determined by the coordinates from $S$ on the attained set $D$. Put
\[
 F_{\leq k}=\sum_{|S|\leq k}F_S,\qquad F_{\leq-1}=0.
\]
For a relative space $B=W/U$, where $U\subseteq W\subseteq\mathcal H$, define
\[
 B_{\leq k}=(W\cap(U+F_{\leq k}))/U,
 \qquad
 \operatorname{Gr}_k B=B_{\leq k}/B_{\leq k-1}.
\]
Here
\begin{itemize}
 \item $F_{\leq k}$ is the space of functions of \emph{order of interaction} at most~$k$; a set $S$ for which $h\in F_S$ is called a \emph{coordinate support} of the function~$h$, and an inclusion-minimal such set is called its \emph{minimal coordinate support};
 \item $B_{\leq k}$ is the subspace of relative classes that have in $\mathcal H$ a representative of order at most~$k$; the family $(B_{\leq k})_k$ is called the \emph{filtration by order of interaction};
 \item $\operatorname{Gr}_k B$ is the \emph{graded component} of order~$k$.
\end{itemize}
\end{definition}

\begin{example}
Let $D=\{-1,1\}^2$ be the complete sign product with coordinates $x_1,x_2$, $U=\operatorname{span}(1)$ and $W=\mathcal H$. Then $F_{\leq0}=\operatorname{span}(1)$, $F_{\leq1}=\operatorname{span}(1,x_1,x_2)$ and $F_{\leq2}=\mathcal H$. Hence $\operatorname{Gr}_1B$ is two-dimensional and is generated by the classes $x_1$ and~$x_2$, and $\operatorname{Gr}_2B$ is one-dimensional and is generated by the class $x_1x_2$.
\end{example}

The induced filtration of a subquotient and the corresponding graded space are standard constructions of filtered algebra~\cite[Section 12.19, Definition 12.19.1, Lemma 12.19.9]{p03b-stacks0120}. The specific feature of the present definition is the choice of the filtration by sets of atomic arguments on the attained domain.

The following theorem shows that the filtration is compatible with the multiplication of functions, computes the dimensions of the graded components, and on a complete product gives an orthogonal decomposition by sets of arguments.

\begin{theorem}[Exact relative order]\label{p03b:b4-2}
\begin{enumerate}
 \item The spaces $F_{\leq k}$ form an increasing multiplicative filtration:
 \[
  F_{\leq k}F_{\leq l}\subseteq F_{\leq\min(n,k+l)}.
 \]
 \item The filtration $B_{\leq k}$ is increasing and terminates in all of $B$.
 \item A nonzero element of $\operatorname{Gr}_k B$ describes a relative class that admits in $\mathcal H$ a representative of order at most $k$ but does not admit a representative of order at most $k-1$.
 \item In finite dimension
 \[
  \dim\operatorname{Gr}_k B=\dim B_{\leq k}-\dim B_{\leq k-1}.
 \]
 \item Let $D$ be a complete finite product with a positive product measure, that is, with the product of measures that are positive at every point of every $X_i$. Then there exists an orthogonal decomposition
 \[
  \mathcal H=\bigoplus_S \mathcal H_S,\qquad
  F_{\leq k}=\bigoplus_{|S|\leq k}\mathcal H_S,
 \]
 where $\mathcal H_S$ are the functions depending only on $S$ and centered in each coordinate from $S$, that is, having zero mean in this coordinate for fixed remaining ones.
 \item Under the conditions of item~5, $\dim\mathcal H_S=\prod_{i\in S}(|X_i|-1)$.
 \item Under the conditions of item~5
 \[
  F_{\leq k}/F_{\leq k-1}
  \simeq\bigoplus_{|S|=k} F_S/\sum_{T\subsetneq S}F_T,
 \]
 and this algebraic quotient does not depend on the choice of the positive product measure.
 \item Under inclusions $U_i\subseteq U_j$, $W_i\subseteq W_j$ and a common filtration $F_{\leq k}$, the natural map $W_i/U_i\to W_j/U_j$ preserves the filtration of the quotient spaces; injectivity of this transition is not required.
\end{enumerate}
\end{theorem}
\begin{proof}
\textit{Item~8.} For a representative $w=u+f$ with $u\in U_i$, $f\in F_{\leq k}$, the inclusions $u\in U_j$, $w\in W_j$ are preserved.

The proof of the remaining items is given in Appendix~\ref{p03b:order-proofs}.
\end{proof}

The product decomposition is the classical Hoeffding--Sobol' decomposition. The general construction with commuting projectors, which includes this decomposition, and the characterization of the order of a function through the minimal number of simultaneously used variables are presented by Kuo et al. \cite[Theorems~2.1, 3.1 and the corollaries of Section~3]{p03b-kuo2010}. Here the order is additionally defined for a relative class with a given denominator. For dependent variables, hierarchically orthogonal generalizations are known under special conditions on the joint law \cite[Sections~2.1--2.3]{p03b-chastaing2012}. They are not assumed on an arbitrary bounded domain. For a positive dependent measure on a complete product the algebraic filtration is preserved, but the product projectors need not be orthogonal in the natural metric.

For dependent inputs, Il Idrissi et al.~\cite[Assumptions~1--2, Theorem~2 and Corollary~1 of the preprint]{p03b-ilidrissi2025} obtain a direct decomposition of the function space under conditions on the intersections of information $\sigma$-algebras and positive definiteness of the matrix characterizing the angles between subspaces. For a continuous law on a complete bounded rectangle with a density bounded above and separated from zero, Ferrere et al.~\cite[Assumption~2.1, Theorems~3.2 and~3.4]{p03b-ferrere2026anova} construct an adapted Riesz basis and explicit subspaces of generalized ANOVA components. These results do not require our relative denominator. At the same time, their conditions on the distribution do not follow from the declaration of an arbitrary attained set of probes.

For smooth functions on a rectangular domain, Antarou Ba et al.~\cite[Theorems~2.1, 2.5--2.6, Appendix~A]{p03b-ba2024} develop the apparatus of Kuo et al.: the absence of a mixed derivative on the whole domain excludes the components containing this pair, and uniform bounds on the derivatives bound the corresponding anchor and ANOVA terms. These are additional conditions of smoothness and of a complete domain, different from the definition of the relative order on a finite attained table. A zero differential response only at separate points does not replace their condition.

\begin{example}
On $D=\{(0,0),(1,1)\}$ the functions $x_1,x_2,x_1x_2$ coincide. Hence the order of the original formula and its minimal coordinate support cannot be determined uniquely from such a restriction: each of the sets $\{1\}$ and~$\{2\}$ is a coordinate support of this function.
\end{example}

In further applications, relative classes on the actual domain are used, and not arbitrary extensions to the complete product.

A relative class may carry one set of arguments or may be composed of contributions of several sets. To distinguish these cases and to count the classes that are accessible separately, pure coordinate supports are introduced.

\begin{definition}[Pure and mixed coordinate supports]\label{p03b:d-pure}
Let $\mathcal H=\bigoplus_S\mathcal H_S$ be an established direct decomposition of the space of functions by sets of atomic arguments (for example, the decomposition of item~5 of Theorem~\ref{p03b:b4-2}), let $U\subseteq\mathcal H$ be the denominator, let $q:\mathcal H\to\mathcal H/U$ be the quotient map, and let
\[
 K_S=q(\mathcal H_S).
\]
Let $B\subseteq\mathcal H/U$ be the actually accessible relative space.
\begin{itemize}
 \item The \emph{pure coordinate support} $S$ in~$B$ is the subspace $B\cap K_S$.
 \item A class from~$B$ that lies in the sum of several spaces $K_S$ but in none of them is called a class with a \emph{mixed coordinate support}.
 \item Let $[g_a]$ be the classes in $\mathcal H/U$ of the coordinate functions of the reading, and let $[f_j]$ be classes from $\mathcal H/U$. The class $[f_j]$ is called \emph{independently accessible} in the given linear class if it belongs to the linear span of the classes $[g_a]$.
\end{itemize}
\end{definition}

\begin{theorem}[Overlap and independent accessibility of coordinate supports]\label{p03b:b4-3}
Let the conditions of Definition~\ref{p03b:d-pure} hold.
\begin{enumerate}
 \item For a chosen set of indices the sum of the corresponding $K_S$ is direct if and only if
 \[
  U\cap\bigoplus_S\mathcal H_S
    =\bigoplus_S(U\cap\mathcal H_S),
 \]
 where both sums are taken over the chosen set.
 \item For the complete decomposition, the condition of item~1 is equivalent to the invariance of $U$ under all the original projectors.
 \item In the case of item~2, the space $B$ decomposes into the sum of its pure coordinate supports if and only if it is stable under the induced projectors.
 \item If the coordinate classes have the form $[g_a]=\sum_{j=1}^q L_{aj}[f_j]$, with $[f_j]$ linearly independent in the quotient by $U$, then
 \[
  \dim\operatorname{span}\{[g_a]\}=\operatorname{rank}L.
 \]
 Here $q$ is the number of the classes $[f_j]$, and not the quotient map.
 \item Under the conditions of item~4, all $[f_j]$ are independently accessible in the given linear class if and only if $\operatorname{rank}L=q$.
\end{enumerate}
\end{theorem}
\begin{proof}
\textit{Item~1.} The sum of images $\sum_Sq(h_S)$ is zero if and only if $\sum_Sh_S\in U$. A separate class is zero if and only if $h_S\in U$. This gives the directness criterion.

\textit{Item~2.} For the complete decomposition, the condition of item~1 means exactly that the denominator is closed under the projectors.

\textit{Item~3.} The analogous condition for $B$ is obtained by decomposing each of its vectors.

\textit{Items~4 and~5.} The formula follows from the identification of independent classes with the coordinate basis of $\mathbb R^q$.
\end{proof}

\begin{example}
Let $\varphi=x_1x_2$, $\psi=x_3x_4$ on a complete sign product, $U=F_{\leq1}$ and $B=\operatorname{span}([\varphi+\psi])$. Both projections of the class $[\varphi+\psi]$ onto $K_{\{1,2\}}$ and $K_{\{3,4\}}$ are nonzero, but $B$ contains no nonzero pure class from these two coordinate supports: the class $[\varphi+\psi]$ has a mixed coordinate support. For a denominator containing $\varphi-\psi$, the two coordinate supports, on the contrary, are identified. Consequently, the number of detected projections is not equal to the number of independently accessible classes.
\end{example}

For a linear reading $L:V\to W$ and a declared direct decomposition $V=\bigoplus_iV_i$, the number of independent directions of the image of a component equals
\[
 \operatorname{rank}(L|_{V_i})=\dim V_i-\dim(V_i\cap\ker L).
\]
Here $L$ and $W$ denote the linear reading and the space of its values. For a joint group of components, the rank of the restriction to their direct sum is used, and not the sum of the individual ranks: the difference is determined by the kernel of the map of addition of the images. For a relative class the consistent induced map into $W/L(U)$ is applied. The possibility of reading a component from the complete input requires a separate vanishing of its distinctions on the complete kernel of the reading.

Metric criteria of overlap and purity are given in Appendix~\ref{p03b:order-proofs}. The rank of a projection does not replace the dimension of the pure intersection.

The order of interaction is bounded by the structure of the operators: a product adds the orders, a polynomial of degree $d$ increases the order at most $d$ times, and affine operations do not form new classes. The following definition specifies the quantities by which this is measured in the computation graph.

\begin{definition}[Degree of composition and order multiplier]\label{p03b:b4:d-degree}
Let a finite computation graph be given, and let each node $v$ be assigned a \emph{polynomial approximant} $P_v$, a polynomial of degree at most $d_v$ in the inputs of the node, approximating its operator. The \emph{degree of composition} at node~$v$ is the number $D_v$ given by the recursion
\[
 D_v=d_v\max_{p\to v}D_p,
\]
where the primary inputs have degree $1$, the constants have degree~$0$, and $p\to v$ means that node $p$ feeds an input to node~$v$. Under the declared equivariant contracts of Theorem~\ref{p03b:b3-6}, the \emph{order multiplier} of a node is the number $r_v\geq1$: $1$ for transport, $2$ for a bilinear operator, $\max(1,\max_O r_O)$ for a pointwise permutation map.
Here
\begin{itemize}
 \item $\delta_v$ is the \emph{local error} of the approximant $P_v$ on the actual arguments;
 \item $L_v$ is the Lipschitz constant of the approximant $P_v$;
 \item $e_v$ is the \emph{composition error} of the approximants at node~$v$;
 \item $r_O$ is the exponent of the orbit of channels $O$ in the law of pointwise nonlinearity of Theorem~\ref{p03b:b3-6}: the orbit has cardinality $2^{r_O}$.
\end{itemize}
\end{definition}

\begin{theorem}[Operator laws of order and localization]\label{p03b:b4-4}
\begin{enumerate}
 \item On a complete product, for $f\in\mathcal H_S$ and $g\in\mathcal H_T$ the product satisfies
 \[
  fg\in\bigoplus_{S\triangle T\subseteq J\subseteq S\cup T}\mathcal H_J.
 \]
 \item For a polynomial operator of degree at most $d$ in input coordinates of order at most $m$, the output belongs to $F_{\leq dm}$.
 \item On a binary sign product, the possible output indices of such an operator are symmetric differences of at most $d$ input indices, with admissible repetitions.
 \item In a finite computation graph with polynomial approximants $P_v$ of degree at most $d_v$, the degree of the composition at node $v$ does not exceed $D_v$.
 \item If the local error on the actual arguments does not exceed $\delta_v$, and $\operatorname{Lip}P_v\leq L_v$ on pairs of actual and approximate inputs in the maximum norm, the composition error satisfies
 \[
  e_v\leq\delta_v+L_v\max_{p\to v}e_p.
 \]
 \item Under the declared equivariant contracts of Theorem~\ref{p03b:b3-6}, the order of the output of a node obeys a recursion analogous to item~4, with the order multiplier $r_v$ in place of the degree $d_v$.
 \item Under the conditions of item~6, for primary inputs of order at most $1$ a nonzero output of order $n$ requires a path with product of multipliers at least $n$.
 \item Let all paths from a complete live boundary to the output have product of multipliers at most $B$, and let $n>B$; here $B$ is a number, and not a relative space. Then the removal, on all its live messages (Definition~\ref{p03b:d-homogeneous}), of the components of order at least $\lceil n/B\rceil$ eliminates the output coefficient of order $n$, provided that the declared contracts are preserved and the modified states are admissible.
\end{enumerate}
\end{theorem}
\begin{proof}
\textit{Item~1.} In a product of centered basis functions, the coordinates entering exactly one coordinate support preserve centering. On the intersection the product decomposes into a constant and a centered part. This gives the first inclusion.

\textit{Items~2 and~3.} The polynomial law follows from the multiplicativity of the filtration (item~1 of Theorem~\ref{p03b:b4-2}), and the character law from the multiplication of characters.

\textit{Item~4.} Induction over the graph with substitution of polynomials gives the recursion for the degree.

\textit{Item~5.} For the error, we subtract the actual and approximate results through the value of $P_v$ on the actual input and apply the triangle inequality. All bypasses are included in the set of actual arguments.

\textit{Items~6 and~7.} The equivariant law is obtained by induction over the corresponding contracts.

\textit{Item~8.} After the stated removal the initial order does not exceed $\lceil n/B\rceil-1$, and the output order does not exceed $B(\lceil n/B\rceil-1)<n$. Consequently, the coefficient of order $n$ equals zero.
\end{proof}

For Boolean functions on independent blocks, the classical equality of the degree of a composition to the product of the degrees was established by Tal \cite[Lemma~3.1, item~1, p.~7]{p03b-tal2012}. In this particular case the maximal monomial does not cancel, since the inner blocks use disjoint variables. Here an upper bound is used also for overlapping inputs, as well as for various polynomial and declared equivariant operations on a typed graph. Equality of degrees is not asserted in the general case.

The new order need not increase: for signs, $(ab)(bc)=ac$. One quadratic level on each path and affine remaining levels give a degree of at most two. Causality and smoothness by themselves do not give such a bound. For fixed parameters, an affine map does not form new classes relative to the hull of all inputs and constants. An arbitrary deterministic node does not introduce a dependence on a primary argument outside the union of the dependences of all actual inputs. On a bounded domain, the minimal coordinate support of such a dependence may be ambiguous.

The removal of components establishes, under the stated conditions, a collective effect, and not the necessity of each separate component. The order of interaction is neither the depth of the compositional history nor a semantic order. A particular estimate of the mixed coefficient through the degree of an approximant is given in Appendix~\ref{p03b:order-proofs}.

One and the same function of the computation may be executed by different joint realizations, and one physical part of the network may participate in several functions. Therefore a function is described not by a set of nodes, but by a family of admissible actions on already formed data and by the responses of the receiving operator to these actions.

\begin{definition}[Functional ensemble]\label{p03b:alg-ensemble}
Let $f$ be a declared computational purpose. For it the actual formations, the receiving operators (Definition~\ref{p03b:d-probes}), and the families of admissible comparisons of already formed joint data are fixed. For comparable real or probabilistic results we introduce the \emph{contrast} of an action
\[
 d_{f,I}(x)=\mathcal O(F(I(z_x)))-\mathcal O(F(z_x)),
 \qquad I\in\mathcal I_f(x).
\]
Here
\begin{itemize}
 \item $x$ is the context, that is, the probe on which the computation is performed (not to be confused with the context of Definition~\ref{p01:d08});
 \item $\mathcal I_f(x)$ is the family of admissible comparison actions in the context $x$; the letter $I$ here denotes an action, and not a classifier;
 \item $z_x$ is the original complete configuration in the context~$x$;
 \item $F$ is the actual receiving operator;
 \item $\mathcal O$ is the declared subsequent observation.
\end{itemize}
We call the \emph{functional ensemble} the family of actual modes of participation in the given purpose that is described by these contrasts, their domains, common physical arguments, origin, and subsequent use. Types, definedness, and failures are accounted for separately.
\end{definition}

\begin{example}
The simplest functional ensemble consists of one action. Let $\mathcal I_f(x)=\{I\}$, where $I$ replaces the value of one physical slot in $z_x$ by its value on another probe admissible under the contract. Then the ensemble is described by a single contrast $d_{f,I}(x)$, that is, by the change of the subsequent observation of the receiving operator under this replacement, by the domain of this contrast, and by the origin of the replaced value.
\end{example}

A functional ensemble is not a partition of the graph into independent nodes. One group of elements, that is, a set of physical elements of the computation (coordinates, heads, neurons), may participate in several functions, and one function may correspond to different joint realizations. A close problem of describing alternative computations on different domains of inputs is considered in~\cite[Sect.~5, Definition~1]{ltint-alg-pislar2025}; there causal models are combined along a partition of the inputs. The present definition also admits simultaneous overlapping participation of groups of elements and considers the complete response of the actual receiving operator. The identification of meaning and the historical usefulness in training require additional conditions. Changing the original words does not replace changing a previously formed operand.

If the actions can be applied jointly, the complete change of the response under several changes decomposes into contributions of all their subsets. The contribution of a subset that does not reduce to the contributions of its parts is called a joint finite difference.

\begin{definition}[Joint finite differences]\label{p03b:b4:d-joint}
Let $I$ be a finite set of changes, and for each $S\subseteq I$ let there be an actual joint action $I_S$ on one consistent format. Put
\begin{align*}
 Q_S&=\mathcal O(F(I_S(z))) &&\text{--- observed result of the joint action},\\
 m_T(Q)&=\sum_{S\subseteq T}(-1)^{|T|-|S|}Q_S &&\text{--- joint finite difference}.
\end{align*}
Here
\begin{itemize}
 \item $z$ is the original configuration, and $F$ and $\mathcal O$ are the receiving operator and the observation of Definition~\ref{p03b:alg-ensemble};
 \item $m_T(Q)$ is the \emph{joint finite difference} over the set of changes $T\subseteq I$.
\end{itemize}
The family of the quantities $Q_S$ over all $S\subseteq I$ is called the \emph{Boolean catalog}, and each of these quantities is called its \emph{row}.
\end{definition}

\begin{proposition}[Joint finite differences]\label{p03b:alg-mobius}
In the notation of Definition~\ref{p03b:b4:d-joint}:
\begin{enumerate}
 \item the complete change equals the sum of the joint finite differences over all nonempty sets of changes:
 \[
  Q_I-Q_\varnothing=\sum_{\varnothing\ne T\subseteq I}m_T(Q);
 \]
 \item for two changes the joint difference equals $Q_{12}-Q_1-Q_2+Q_\varnothing$.
\end{enumerate}
\end{proposition}
\begin{proof}
\textit{Item~1.} This is M\"obius inversion on a Boolean lattice~\cite{p03b-rota1964}. The coefficient of $Q_S$ in the sum of all $m_T$ equals $(1-1)^{|I\setminus S|}$; it is one for $S=I$ and zero otherwise. Subtracting the empty term gives the statement.

\textit{Item~2.} This is the definition of $m_T(Q)$ for $T=I=\{1,2\}$.
\end{proof}

The squared norm of the aggregate response contains cross scalar products between all these differences, including negative ones. Therefore the sums of norms of single effects do not give the aggregate effect. If an independent target result $P_S$ is given for each row, then the same identity applies to $Q_S-P_S$. For an invariant target, the difference of the complete response is checked, and if invariance is required for each replacement, each row is checked. If a joint action is undefined or the order matters, the missing Boolean catalog is not completed. The actual pairs and sequences on consistent common arguments are compared.

A complete Boolean catalog is not always available. Then the participation of a group of elements is measured over separate admissible pairs of probes: how strongly the complete response changes and how much this change is directed along the target contrast.

\begin{definition}[Contextual participation of a group of elements]\label{p03b:alg-participation}
Let $A$ be a \emph{group of elements}, that is, a set of physical elements of the computation (coordinates, heads, neurons). Define
\begin{align*}
 M_f(A)&=\mathbb E_{\lambda_{f,A}}\|\Delta_{f,A}\|^2 &&\text{--- mean square of the change of the response},\\
 p_f(A;\epsilon)&=\Pr_{\lambda_{f,A}}\{\|\Delta_{f,A}\|>\epsilon\} &&\text{--- frequency of changes exceeding the threshold}.
\end{align*}
If there is an independent nonzero \emph{target contrast} $d_f(h)$, put
\[
 \alpha_{f,A}(h)=
 \frac{\langle\Delta_{f,A}(h),d_f(h)\rangle}{\|d_f(h)\|^2},
 \qquad
 r_{f,A}(h)=\Delta_{f,A}(h)-\alpha_{f,A}(h)d_f(h).
\]
Here
\begin{itemize}
 \item $\mathcal H_{f,A}$ is the declared catalog of admissible pairs $h$ under a \emph{consistent background}, that is, under a state of the remaining elements that is the same for both members of the pair;
 \item $\Delta_{f,A}(h)$ is the difference of the complete responses in the pair~$h$;
 \item $\lambda_{f,A}$ is a fixed measure of pairs;
 \item $\epsilon>0$ is a threshold;
 \item $\alpha_{f,A}(h)$ is the coefficient of the projection of the change onto the target contrast;
 \item $r_{f,A}(h)$ is the remainder of this projection.
\end{itemize}
\end{definition}

The following lemma decomposes the deviation of the change of the response from the target contrast into a scale error along the target and a remainder.

\begin{lemma}[Decomposition of the deviation from the target]\label{p03b:b4:l-residual}
If $d_f(h)\ne0$, then
\begin{equation}\label{p03b:alg-D2}
 \|\Delta_{f,A}-d_f\|^2
 =(\alpha_{f,A}-1)^2\|d_f\|^2+\|r_{f,A}\|^2 .
\end{equation}
\end{lemma}
\begin{proof}
By the choice of $\alpha_{f,A}(h)$ the remainder $r_{f,A}(h)$ is orthogonal to $d_f(h)$. Therefore $\Delta_{f,A}-d_f=(\alpha_{f,A}-1)d_f+r_{f,A}$ is a sum of orthogonal vectors, and equality~\eqref{p03b:alg-D2} follows from the Pythagorean theorem.
\end{proof}

A positive $M_f(A)$ establishes the causal influence of the declared change in the given physical contract, but by itself does not prove the correctness of the semantic use. For a zero target, the norm of the change itself is checked. The quantity $\alpha_{f,A}$ is neither a probability nor a share of a component of the computation: it may be negative or greater than one. The frequency $p_f$ refers to the declared contexts, and not to a choice of semantic interpretation. An empty catalog means the absence of an estimate, and not zero participation. A comparison of groups of elements with different measures requires a common measure or a justified reweighting. If a group of elements cannot be changed independently, an admissible joint change is considered, or the single estimate remains undefined.

The contribution of a group of elements may depend on which other groups are already acting. Therefore the difference upon adding a group is considered on a given background.

\begin{definition}[Conditional difference]\label{p03b:b4:d-conditional}
Let $A$ and $B$ be groups of elements, let both realizations be admissible under one consistent background, and let the change of $A$ have a declared physical origin. The \emph{conditional difference} of adding the group of elements $A$ on the background $B$ is
\[
 d_f(A\mid B)=Q_{B\cup A}-Q_B.
\]
If $A$ consists of one element, the conditional difference is called \emph{single}.
\end{definition}

\begin{proposition}[Participation under different backgrounds]\label{p03b:alg-D3}
\begin{enumerate}
 \item For every sequence of actual comparisons $z_0,\ldots,z_m$ with a common contract
 \[
  Q(z_m)-Q(z_0)=\sum_{j=1}^m(Q(z_j)-Q(z_{j-1})).
 \]
 \item Consequently, a nonzero joint effect excludes zero effects of all steps of such a sequence.
 \item In a complete Boolean catalog all $Q_S$ coincide if and only if all conditional single differences equal zero on all backgrounds.
\end{enumerate}
\end{proposition}
\begin{proof}
\textit{Item~1.} The equality is a telescoping.

\textit{Item~2.} If all the summands of the sum in item~1 equal zero, then its left-hand side also equals zero.

\textit{Item~3.} For a Boolean catalog it suffices to add elements successively to the empty set; the converse statement is immediate. For an incomplete catalog the conclusion refers only to the actually connected comparisons.
\end{proof}

For intersecting groups of elements an actual joint action with consistent common data is required. If the result depends on the order, the comparisons are indexed by the order. In particular, a zero response to the change of one copy on one background does not exclude an essential joint participation. For a finite catalog of groups of elements given in advance, one can single out the family of inclusion-minimal sufficient groups. Sufficiency means the actual formation, reading, all required contrasts, preservation of independent arguments, and transport. If the family of sufficient groups is nonempty, it has minimal elements. They may overlap, and their union need not be admissible. This is not a statement about the existence of a unique local carrier and not a cost minimization.

\subsubsection{Identification of Functional Interactions}

In this part, interactions are recovered from responses. First the marked response is defined (Definition~\ref{p03b:b4:d-response}). Then Theorem~\ref{p03b:b4-5} recovers pairs of linear factors from quadratic responses, and Proposition~\ref{p03b:b4-6} gives a graph criterion of additive separability.

The response of the actual reader to a smooth change of the input is described by its derivatives with respect to the parameter of the change. These derivatives serve as the data from which interactions are recovered.

\begin{definition}[Marked response]\label{p03b:b4:d-response}
Let $x(t)$ be an independently declared parametrized family of admissible inputs, and let $R$ be the actual reader (Definition~\ref{p03a:d4}). If $R\circ x$ is of class $C^k$, its $k$-linear derivative with respect to the parameters at a fixed point is called the \emph{marked response}.
\end{definition}

Under a consistent transport of the whole family of inputs and observations, the function of the parameters does not change. Therefore its derivatives coincide or are transported by the corresponding linear output contract. This is not a statement about the invariance of the ordinary Hessian under an arbitrary nonlinear change of coordinates: in general, additional chain rule terms appear.

A quadratic response equal to the product of two linear forms describes the interaction of two linear features. To state when these features are recovered from the responses themselves, we introduce the language of lines and profiles.

\begin{definition}[Lines, profiles, and dictionary of pairs of lines]\label{p03b:b4:d-dictionary}
Let $B$ be a finite-dimensional real space; in this part the letter $B$ denotes only this space. The \emph{line} of a nonzero covector $\alpha\in B^*$ is its linear span. Consider a family of quadratic forms on $B$, each of which is a linear combination of the products $\alpha_j(v)\beta_j(v)$, $j=1,\ldots,r$, with coefficients $c_{lj}$, where $l$ is the number of the form. The \emph{profile} of the $j$-th summand is the vector $c_j=(c_{lj})_l$ of its coefficients in all forms of the family. The \emph{dictionary of pairs of lines} is the set of unordered pairs formed by the lines of the covectors $\alpha_j$ and $\beta_j$, $j=1,\ldots,r$, and the \emph{correspondence} of the dictionary is the assignment to each pair of lines of the profile of its summand.
\end{definition}

\begin{theorem}[Identification of linear factors from quadratic responses]\label{p03b:b4-5}
\begin{enumerate}
 \item Let $q(v)=\alpha(v)\beta(v)$, where $\alpha,\beta$ are independent covectors of a finite-dimensional space $B$. Then the symmetric form $q$ has rank two and signature $(1,1)$ on the nondegenerate quotient, that is, on the quotient space of $B$ by the kernel of the form.
 \item Conversely, every symmetric form of rank two and signature $(1,1)$ on the nondegenerate quotient decomposes into a product of two independent linear forms, and the pair of their lines is unique up to permutation and mutual scaling.
 \item More generally, let a family of exact quadratic responses be given:
 \[
  q_l(v)=\sum_{j=1}^r c_{lj}\alpha_j(v)\beta_j(v).
 \]
 If all $2r$ covectors are independent and the nonzero profiles $c_j=(c_{lj})_l$ are pairwise nonproportional, the family of forms determines the dictionary of pairs of lines and their correspondence up to permutations and scalings.
\end{enumerate}
\end{theorem}

The proof is given in Appendix~\ref{p03b:pencil-proof}.

The first statement uses the uniqueness of factorization of polynomials. The second part is an application of Theorem 4.1 of De Lathauwer on the identifiability of block tensor decomposition \cite[Section~4, Theorem~4.1]{p03b-delathauwer2008}. The joint separation of blocks by means of a matrix pencil and the conditions of full rank and nonproportional profiles are known; see also the general results on block diagonalization \cite{p03b-fang2025,p03b-caili2021}. Further identifiability criteria for such tensor decompositions are obtained by Domanov and De Lathauwer \cite[Theorems~2.5--2.6, item~5]{p03b-domanov2020}; after restriction to the common space of covectors, their condition of full total rank is applicable to the present family. The more general criterion for blocks of arbitrary third rank \cite[Theorems~2.1, 2.8]{p03b-domanov2024} should not be applied automatically to this special family, in which all slices within one block are proportional. The special passage from identified symmetric blocks of rank two to pairs of linear factors consists in applying the first part of the theorem. Here this apparatus is used for the declared marked operator responses, and not for a statement about the identification of the entire computational scheme. In causal models nonproportional profiles are also used for a different problem, that of selecting relevant variables \cite[Theorem~24, condition~(15)]{p03b-massidda2026mise}; this is not identical to the decomposition of quadratic responses.

The premises of the theorem are essential. For proportional profiles ambiguity is possible, for example
\[
 xy+zw=x(y+w)+(z-x)w.
\]
Common factors may also admit an arbitrary change of basis of the remaining lines. The stability of an undetermined pencil without control of conditioning and gaps is not asserted. For the canonical decomposition of tensors into rank-one summands, rigorous results are known on the numerical instability of methods based on a matrix pencil \cite[Theorem~1.2, Section~6]{p03b-beltran2019}. This result refers to the indicated class of decompositions, and not to the exact criterion proved here for two-dimensional blocks. Identification from marked responses does not mean identification of a unique internal computation graph.

The response on a pair of arguments is additive if it decomposes into a sum of a function of the first argument and a function of the second; then the arguments do not interact. On an attained set of pairs this is checked by the cycles of a bipartite graph.

\begin{definition}[Bipartite graph of pairs and alternating sum]\label{p03b:b4:d-cycle}
Let $A\subseteq U\times V$ be the attained set of pairs in a fixed context and $y:A\to\mathbb R$; here $U$ and $V$ are the sets of values of the left and right arguments. The \emph{bipartite graph} of the set $A$ is the graph with parts $U$ and $V$ whose edges are the pairs $(u,v)\in A$. The \emph{alternating sum} of the function $y$ along a cycle $u_1,v_1,u_2,v_2,\ldots,u_m,v_m,u_1$ of this graph is
\[
 y(u_1,v_1)-y(u_2,v_1)+y(u_2,v_2)-\cdots+y(u_m,v_m)-y(u_1,v_m).
\]
\end{definition}

\begin{proposition}[Graph criterion of additive separability]\label{p03b:b4-6}
In the notation of Definition~\ref{p03b:b4:d-cycle}:
\begin{enumerate}
 \item the representation
 \[
  y(u,v)=a(u)+b(v)
 \]
 on $A$ exists if and only if the alternating sum of $y$ along every cycle of the bipartite graph $A$ equals zero;
 \item it suffices to check the fundamental cycles with respect to a spanning forest.
\end{enumerate}
\end{proposition}
\begin{proof}
\textit{Item~1.} Under the stated representation the values of the potentials cancel along every cycle. Conversely, in each component we choose a root and assign potentials along a spanning tree by the condition $p(u)-p(v)=y(u,v)$. For each edge outside the tree, consistency is equivalent to the vanishing of the sum on the fundamental cycle that it forms, and this sum equals zero by assumption. Put $a=p$ on the left part and $b=-p$ on the right part.

\textit{Item~2.} In the proof of item~1, the vanishing of the sums on the fundamental cycles only was used.
\end{proof}

In the finite problem this is the classical criterion for the existence of vertex potentials: the space of gradients is the orthogonal complement of the space of cycles; see the exposition of this apparatus in \cite[Section~III.9, properties~S1--S3]{p03b-dorfler2018}. Here it is applied to the attained bipartite graph of arguments. An analogous problem of additive edge labeling with values in finite cyclic groups was solved by Dickenstein and Tobis \cite[Definition~2.1, Theorem~2.8, Section~3]{p03b-dickenstein2010}; in the bipartite case the condition reduces to equality of alternating sums over cycles modulo the corresponding modulus. Here the values are real, and the vertices and edges correspond to the declared arguments and actually attained combinations. For several labels of one pair, coincidence of $y$ is required, which can be accounted for by parallel edges and cycles of length two. If a common denominator $U_0$ is given, the exact test of membership in the sum of the algebras of functions of the left and right arguments and $U_0$ is given by the contrasts annihilating this sum (in the finite case, by a rank test). For a variable context, the test is applied along its fibers with preservation of the common restrictions on functions. On a forest the cycle test is empty. An injective context can also make any such explanation admissible. Observational nonadditivity does not establish causal participation under independent substitutions outside the declared domain.

\subsection{Stability, Sensitivity, and Transport}\label{p03b:b5}

Exact equality relations describe the information structure but do not give a quantitative estimate of its stability. For such estimates one must introduce metrics on labeled functions and actual observations, as well as conditions of separability and regularity. Below these conditions are declared separately for each result.

First, Theorem~\ref{p03b:b5-1} gives conditions under which an approximate observation preserves the distinctions of an independent signature. Then the metric representation of a relative class is introduced (Definition~\ref{p03b:d-metric}), and Theorem~\ref{p03b:b5-2} estimates the stability of the relative space. Theorem~\ref{p03b:b5-3} describes the form of functional sensitivity, and Lemma~\ref{p03b:l-fisher} its probabilistic analogue. Theorems~\ref{p03b:b5-4} and~\ref{p03b:b5-5} describe the transport of within-fiber variability and the observational transport of interventions. At the end the quadratic sensitivity of an ensemble is defined (Definition~\ref{p03b:alg-D4}, Lemma~\ref{p03b:l-trace}), and Theorem~\ref{p03b:alg-A2} estimates the complete response along an admissible change.

The exact inclusion of relations $E_R\subseteq E_P$ is unstable: an arbitrarily small change of the observation can merge or separate probes. A stable conclusion is possible if the ideal observation separates the classes of the signature with a gap. The following definition specifies such a gap in metric and in probabilistic form.

\begin{definition}[Observation gap and separability of response laws]\label{p03b:b5:d-gap}
Let $D$ be a finite domain of probes, let $P$ be an independent signature on~$D$ (Definition~\ref{p03b:d-signature}), and let the values of the observations lie in a metric space with distance~$d$.
\begin{enumerate}
 \item The ideal observation $R_0$ \emph{separates the signature with gap}~$\gamma$ if
 \[
  d(R_0(x),R_0(y))\geq\gamma>0
  \quad\text{for }P(x)\ne P(y).
 \]
 \item Let $p_{s,c}$ be an independently given \emph{response law} for signature $s$ and context $c$ on a finite set of outcomes, and let the actual \emph{forecast} have the form $Q(R(x),c)$ on the complete declared interface. For a signature taking at least two values, the \emph{probabilistic gap} is the number
 \[
  \kappa=\min_{s\ne s'}\max_c
        \left[\operatorname{KL}(p_{s,c}\|r)
                 +\operatorname{KL}(p_{s',c}\|r)\right],
  \qquad r=\tfrac12(p_{s,c}+p_{s',c}).
 \]
\end{enumerate}
Here
\begin{itemize}
 \item $R_0$ is the ideal observation with which the actual observation~$R$ is compared;
 \item $\gamma$ is the gap between the values of $R_0$ on probes of different classes of the signature;
 \item $c$ is the context, that is, an additional argument under which the response is computed;
 \item $Q(R(x),c)$ is the response law that the actual computation produces; the words ``on the complete declared interface'' mean that the forecast depends on the probe~$x$ only through the value $R(x)$;
 \item $\operatorname{KL}$ is the Kullback--Leibler divergence, and $r$ is the mean of the two response laws.
\end{itemize}
\end{definition}

\begin{theorem}[Preservation of distinguishability with a gap]\label{p03b:b5-1}
Let $P$ be an independent signature on a finite $D$.
\begin{enumerate}
 \item Let the ideal observation $R_0$ separate the signature with gap~$\gamma$.\newline If $\sup_x d(R(x),R_0(x))\leq e<\gamma/2$, then $E_R\subseteq E_P$.
 \item If the contexts are finite and separate all distinct signatures, that is, for any $s\ne s'$ there is a context $c$ with $p_{s,c}\ne p_{s',c}$, then $\kappa>0$.
 \item Let all pairs $(x,c)$ have weight $\mu(x,c)\geq m>0$. Under
 \[
  \sum_{x,c}\mu(x,c)\operatorname{KL}
      (p_{P(x),c}\|Q(R(x),c))<m\kappa
 \]
 we also have $E_R\subseteq E_P$.
 \item Let $\nu$ be a positive probability measure on all labels and $E_R\subseteq E_P$. Then
 \[
  H(R)-H(P)=H(R\mid P)\geq0,
 \]
 where the entropies are computed with the natural logarithm.
 \item Under the conditions of item~4, the equality $H(R)=H(P)$ holds if and only if $E_R=E_P$.
 \item Under the conditions of item~4, for a strict inclusion the difference is at least $2\nu_{\min}\log2$.
\end{enumerate}
Here $H(R)$ and $H(P)$ are the entropies of the distributions of the values of $R$ and~$P$ under the measure~$\nu$, $H(R\mid P)$ is the conditional entropy, and $\nu_{\min}$ is the smallest mass of a label.
\end{theorem}
\begin{proof}
\textit{Item~1.} The metric conclusion follows from $d(R(x),R(y))\geq\gamma-2e>0$ on different target classes.

\textit{Item~2.} Positivity of $\kappa$ follows from finiteness and separability.

\textit{Item~3.} If different signatures give the same $R$, then on a separating context the actual forecast $q$ for them coincides. For $p,p'$ and $r=(p+p')/2$ the identity holds
\[
 \operatorname{KL}(p\|q)+\operatorname{KL}(p'\|q)
 =\operatorname{KL}(p\|r)+\operatorname{KL}(p'\|r)
   +2\operatorname{KL}(r\|q).
\]
If the left-hand side is infinite, the lower bound is also valid. Hence the contribution of two labels to the loss is at least $m\kappa$, which contradicts the condition. The hidden target signature is not supplied to the model as an additional argument.

\textit{Items~4--6.} For the entropy statement we apply the chain rule to the factorization of $P$ through $R$. The conditional entropy $H(R\mid P)$ equals zero exactly when, on labels of positive mass, $R$ is determined through $P$, that is, when $E_R=E_P$. Under a strict refinement in some $P$-class of mass $c$ there are two $R$-atoms of masses $a,b\geq\nu_{\min}$. Their contribution is at least
\[
 a\log\frac{a+b}{a}+b\log\frac{a+b}{b}.
\]
The partial derivatives of this expression with respect to $a,b$ are nonnegative, hence the minimum on this region is attained at $a=b=\nu_{\min}$.
\end{proof}

In the probabilistic part the doubled Jensen--Shannon divergence for equal weights is used \cite[Formulas~(3.8), (3.14), (4.1)]{p03b-lin1991}. The identity for the decomposition of the total risk relative to the mean measure is a particular case of the compensation identity \cite[Formula~(9), Section~II]{p03b-topsoe2000} and, in the general form for a mixture of distributions, of \cite[Theorems~6.1, 9.1, Formulas~(6.27), (9.47)]{p03b-topsoe2001} and \cite[Formula~(121)]{p03b-nielsen2020}. Here these known relations give a threshold for the preservation of a signature on a labeled interface under the declared weights and separating contexts.

The metric impossibility of recovering different targets on one fiber is related to the known estimate of half the diameter of the target function on the fibers \cite[Section~5.1, Theorem~7]{p03b-freytes2026v4}. Here the declared gap of the ideal observation and a separate probabilistic contract (Definition~\ref{p03b:d-contract}) are used. These conclusions preserve the required distinctions, but not necessarily the exact fibers of the observation. Discontinuity of the common information is known for information lattices \cite[Proposition~19]{p03b-delsol2024}; here this construction is applied to marked operator observations.

\begin{example}
If the joint table $I,R$ has mass $1/2$ at $(0,0),(1,1)$, the common factor has two classes. Adding an arbitrarily small positive mass at $(0,1)$ connects the bipartite graph of probes (Definition~\ref{p03b:d-selection}) and destroys the nonconstant common factor. Similarly, on two fixed labels the constant $R$ and $R_\varepsilon(x)=\varepsilon x$ can be arbitrarily close but have different exact fibers.
\end{example}

Hence the stability of the exact classification does not follow from the closeness of observations or laws alone.

To estimate the stability of the relative space (Definition~\ref{p03b:d-relative}), it is represented in a metric. For this, a scalar product is chosen on labeled functions, the projection onto the denominator is subtracted from the coordinate functions, and the linear span of the remainders is taken.

\begin{definition}[Metric representation of a relative class]\label{p03b:d-metric}
Fix a finite-dimensional Hilbert space of labeled functions, a denominator $D_0$, and a coordinate table $X$ in orthonormal coordinates of this metric. Define
\[
 Y=X(\operatorname{id}-P_{D_0}),\qquad B=\operatorname{row}Y.
\]
Here
\begin{itemize}
 \item $X$ is the \emph{coordinate table}, that is, the matrix whose rows are the coordinate functions of the state on the probes;
 \item $P_{D_0}$ is the orthogonal projector onto the denominator;
 \item $Y$ is the table of remainders of the coordinate functions after subtracting their projection onto the denominator;
 \item $B$ is the relative space in the \emph{metric representation};
 \item $P_B=Y^+Y$ is the projector onto the relative space, where $Y^+$ is the pseudoinverse matrix.
\end{itemize}
\end{definition}

The identity $Y^+Y=P_{\operatorname{row}Y}$ follows from the classical defining relations of the pseudoinverse matrix~\cite[Theorem 1, equations (3)--(6)]{p03b-penrose1955}; the choice of the denominator and of the metric is declared separately.

The relative space must not depend on the choice of coordinates of the state. The following lemma shows that it is preserved under an affine change of coordinates whose shift lies in the denominator.

\begin{lemma}[Transport of the metric representation]\label{p03b:b5:l-metric-change}
For $X'=AX+S$ with invertible $A$ and rows $S$ in $D_0$ we have $Y'=AY$, so that $B$ and $P_B$ are preserved.
\end{lemma}
\begin{proof}
The rows of $S$ lie in $D_0$, hence $S(\operatorname{id}-P_{D_0})=0$ and $Y'=AX(\operatorname{id}-P_{D_0})=AY$. An invertible matrix $A$ does not change the row space, and the projector $P_B$ is determined by the space~$B$.
\end{proof}

The singular values of $X$ themselves are not invariants under a general linear change of coordinates.

In estimation from data, the table $Y$ is known with error, and distances are computed from values on a finite list of probes. The following definition specifies the condition under which such an evaluation nearly preserves distances, and the ratio of distances that is compared in this case.

\begin{definition}[Two-sided bound of the evaluation]\label{p03b:b5:d-embedding}
Let $E$ be a linear evaluation, that is, a linear map taking a function to the list of its values on a list of probes (Proposition~\ref{p03b:b3-5}). The evaluation $E$ satisfies on a linear space of functions a \emph{two-sided bound} with constant~$\eta$ if on it
\[
 (1-\eta)\|f\|^2\leq\|Ef\|^2\leq(1+\eta)\|f\|^2,
 \qquad 0\leq\eta<1.
\]
For a subspace $K$ and a function $v$ whose distance to the denominator is nonzero, put
\[
 \mathcal R(v)=\frac{\operatorname{dist}(v,D_0+K)^2}
                     {\operatorname{dist}(v,D_0)^2}.
\]
Here
\begin{itemize}
 \item $\operatorname{dist}(v,U)$ is the distance from $v$ to the subspace $U$ in the chosen Hilbert metric;
 \item $\mathcal R(v)$ is the share of the squared distance to the denominator that remains after adding the subspace~$K$ to it;
 \item $\widehat{\mathcal R}(v)$ is the \emph{evaluated version} of this ratio, in which the distance to the subspace $U$ is replaced by $\inf_{u\in U}\|E(v-u)\|$.
\end{itemize}
\end{definition}

\begin{theorem}[Stability of the relative space]\label{p03b:b5-2}
Let $\operatorname{rank}Y=r>0$, let $s$ be the minimal positive singular value of $Y$, and let $\|\widehat Y-Y\|\leq e$ in the operator norm. Let $\widehat P$ be the projector onto the $r$ leading right singular directions of $\widehat Y$.
\begin{enumerate}
 \item The following bound holds:
 \[
  \|P_B-\widehat P\|\leq
  \begin{cases}
  e/(s-e),& e<s/2,\\
  1,& e\geq s/2.
  \end{cases}
 \]
 \item For $e<s/2$ a threshold between $e$ and $s-e$ recovers the rank $r$.
 \item If, in addition, $\operatorname{rank}\widehat Y=r$, then $\|P_B-\widehat P\|\leq e/s$.
 \item Let a linear evaluation $E$ satisfy the two-sided bound on the joint sum of the spaces under study and the denominator. Then the same factors bound the squared distances to any subspace inside the given sum.
 \item Under the conditions of item~4, the evaluated version of the ratio $\mathcal R(v)$ differs from it by at most $2\eta/(1+\eta)$.
 \item Under the conditions of item~4, the corresponding eigenvalues of the distance forms on consistent relative spaces, as well as their complements to one, obey the same bound.
\end{enumerate}
\end{theorem}
\begin{proof}
\textit{Item~2.} We extend the list of singular values by zeros if necessary. The variational characterization of singular values gives $\sigma_{r+1}(\widehat Y)\leq e$ and $\sigma_r(\widehat Y)\geq s-e$.

\textit{Item~1.} For $e<s/2$ denote by $\widehat U_r,\widehat V_r$ the matrices of leading left and right singular vectors, and by $\widehat\Sigma_r$ the diagonal matrix of the corresponding singular values. From $(\operatorname{id}-P_B)Y^\top=0$ it follows that
\[
 (\operatorname{id}-P_B)\widehat V_r
 =(\operatorname{id}-P_B)(\widehat Y-Y)^\top
   \widehat U_r\widehat\Sigma_r^{-1}.
\]
The right-hand side has norm at most $e/(s-e)$. For orthogonal projectors of the same rank, the norms of $(\operatorname{id}-P_B)\widehat P$ and $P_B(\operatorname{id}-\widehat P)$ equal $\|P_B-\widehat P\|$ and do not exceed one. The equality of the norms follows from the classical description of principal angles: for spaces of equal dimension both norms equal the sine of the largest principal angle \cite[Lemma~2.8, Theorem~2.9]{p03b-knyazev2006}. The case $r=0$ is not covered by the conditions of the theorem: then $Y=0$, all singular values of $\widehat Y$ do not exceed $e$, and a threshold above $e$ gives rank zero.

\textit{Item~3.} For $\operatorname{rank}\widehat Y=r$ we have $\widehat Y(\operatorname{id}-\widehat P)=0$, hence multiplying the equality
\[
 Y(\operatorname{id}-\widehat P)
 =(Y-\widehat Y)(\operatorname{id}-\widehat P)
\]
by $Y^+$ gives the bound $e/s$.

\textit{Items~4--6.} We apply the two-sided bound to $v-u$ and take the infimum over $u$ in the corresponding subspace. The ratio changes within the factors $(1-\eta)/(1+\eta)$ and $(1+\eta)/(1-\eta)$. Denote the first factor by $a=(1-\eta)/(1+\eta)$. Both ratios belong to $[0,1]$, hence $a\mathcal R\leq\widehat{\mathcal R}\leq\min(\mathcal R/a,1)$. For $\mathcal R\leq a$ the difference from above does not exceed $(1/a-1)a=1-a$, and for $\mathcal R>a$ it does not exceed $1-\mathcal R<1-a$. The difference in the opposite direction also does not exceed $1-a=2\eta/(1+\eta)$. Injectivity of $E$ on the common sum allows us to apply the variational principle to the consistent quotient spaces.
\end{proof}

The estimation of the perturbation of singular subspaces belongs to the classical theory of Wedin \cite{p03b-wedin1972}; see the formulation of the deterministic bound in \cite[Theorem~2, Formula~(2)]{p03b-wang2024wedin}. The elementary particular estimate given here does not claim an optimal constant. The stochastic improvements of the last work require additional conditions on the noise and are not used here.

If the denominator is also estimated, the error $\widehat Y-Y$ includes the contribution of the change of its projector, with $\|\widehat Y-Y\|\leq\|\widehat X-X\|+\|X\|\|\widehat P_{D_0}-P_{D_0}\|$ for orthogonal projectors. Poor conditioning of the change of coordinates may worsen the stability for a fixed absolute error. The exact rank of the estimated space does not by itself ensure the preservation of metric quantities.

A two-sided bound on the norm on the joint sum is a standard condition of subspace embedding; see Woodruff \cite[arXiv version v3, Section~2.1, Definition~1, Section~2.5, Formula~(10)]{p03b-woodruff2014}. In particular, approximate least squares methods use this condition on the space containing both the columns of the matrix and the right-hand side. Here an already verified deterministic condition on the common sum of functions is assumed, and not a random scheme of constructing the embedding. Related estimates of the change of angles under a change of the scalar product are given by Lin and Sinnamon \cite[Corollary~2.5, Theorem~2.6]{p03b-lin-sinnamon2012}; here we use precisely the ratios of squared distances to the embedded spaces with a common denominator.

Additional estimates for the extension of the set of probes, the change of measure, and the moment of stable accessibility are given in Appendix~\ref{p03b:metric-proofs}.

The differential of the complete composition and its causal blocks are given by Theorems~\ref{ltint:p00:f08} and~\ref{ltint:p00:src:a01:thm:causal-jacobian}. For positive normalized aggregation the complete differential of attention of Theorem~\ref{ltint:p00:f10} is applied, including the change of weights. In what follows we study the transport of forms, and not only the differential itself.

The sensitivity form measures how strongly the actual operator responds, to first order, to a change of the state along the direction defined by a function of the relative space. The responses on all labeled states are added with weights, and the magnitude of each response is measured by the output form.

\begin{definition}[Form of functional sensitivity]\label{p03b:b5:d-sensitivity}
Let $F$ be an actual operator of class $C^1$ on the declared complete live boundary (Definition~\ref{ltint:p00:boundary}), $x_s$ labeled states, $J_s=DF(x_s)$, and $G_s$ positive semidefinite output forms. Let $w_s>0$, $\sum_s w_s=1$. For $f\in B$ put
\[
 Lf=(\sqrt{w_s}G_s^{1/2}J_sXf)_s,
 \qquad K=L^*L.
\]
For admissible segments $x_s+tXf$ put also
\[
 \mathcal R_t(f)=
 \sum_s w_s\frac{\|F(x_s+tXf)-F(x_s)\|_{G_s}^2}{t^2}.
\]
Here
\begin{itemize}
 \item $x_s$ is the state on the probe with label~$s$, and $J_s$ is the differential of the operator at this state;
 \item $G_s$ is the form by which the magnitude of the output on the probe~$s$ is measured, and $w_s$ is the weight of this probe;
 \item $B$ is the relative space in the metric representation, and $X$ is the coordinate table (Definition~\ref{p03b:d-metric});
 \item $Xf$ is the direction in the space of the state that corresponds to the function~$f$;
 \item $L$ is the \emph{response operator}, and $K$ is the \emph{form of functional sensitivity};
 \item $\mathcal R_t(f)$ is the \emph{finite sensitivity} at step~$t$.
\end{itemize}
\end{definition}

The direction $Xf$ is considered on a labeled ensemble in a consistent metric; admissibility of a physical intervention does not follow from this automatically.

\begin{theorem}[Functional sensitivity and transport of forms]\label{p03b:b5-3}
In the notation of Definition~\ref{p03b:b5:d-sensitivity} the following statements hold.
\begin{enumerate}
 \item The form $K$ is positive semidefinite and
 \[
  K=P_BX^\top\left(\sum_s w_sJ_s^\top G_sJ_s\right)XP_B|_B.
 \]
 \item The quadratic form $K$ equals the sum of squares of actual linear responses.
 \item Under a consistent affine change of coordinates $X'=AX+S$ with invertible $A$, rows $S$ in $D_0$, and transport of the output forms, the form $K$ is preserved.
 \item For positive definite $G_s$ the kernel of $K$ consists exactly of the directions of zero first-order response on all probes. For semidefinite forms this statement refers to responses up to the metric kernels.
 \item For a positive definite state metric $G$ the form $M=P_BX^\top GXP_B|_B$ is positive definite on $B$.
 \item For $\|\widehat L-L\|\leq\delta$ we have
 \[
  \|\widehat K-K\|\leq(2\|L\|+\delta)\delta.
 \]
 The same bound applies to the eigenvalues; for stability of directions a spectral gap is required.
 \item The finite sensitivity $\mathcal R_t(f)$ tends to $\langle f,Kf\rangle$ as $t\to0$.
 \item If the derivatives in the corresponding output metrics are Lipschitz with constant $M_0$ on the given segments, then
 \[
  \left|\sqrt{\mathcal R_t(f)}-\sqrt{\langle f,Kf\rangle}\right|
  \leq\frac{|t|M_0\|Xf\|^2}{2}.
 \]
\end{enumerate}
\end{theorem}
\begin{proof}
\textit{Items~1 and~2.} The first expression follows by expanding $L^*L$; the quadratic form $\langle f,Kf\rangle=\|Lf\|^2$ is a weighted sum of squares of the responses.

\textit{Item~3.} Under the stated affine change of coordinates $X'f=AXf$, since $f\perp D_0$ and each row of $S$ belongs to $D_0$. The relative space $B$ is preserved by Lemma~\ref{p03b:b5:l-metric-change}, that is, by the formula $Y'=AY$. The chain rule and the transport of metrics preserve the squares of the response.

\textit{Item~4.} The kernel of $K=L^*L$ coincides with the kernel of $L$, and for positive definite $G_s$ the equality $Lf=0$ means $J_sXf=0$ for all~$s$.

\textit{Item~5.} On $B$ the map $X$ is injective, since $Xf=Yf$ and $\ker Y\cap\operatorname{row}Y=0$. This gives positive definiteness of $M$.

\textit{Item~6.} The perturbation estimate is obtained by expanding $\widehat L^*\widehat L-L^*L$.

\textit{Items~7 and~8.} The last estimate follows from the first-order integral remainder and the reverse triangle inequality in the direct sum of the output spaces; the limit of item~7 follows from it as well.
\end{proof}

The averaging of quadratic forms of the Jacobian and their spectral comparison with the input metric are known in the active subspace method for vector-valued functions: Zahm et al. \cite[Propositions~2.5--2.6, Formula~(2.10)]{p03b-zahm2020}. There a mean-square approximation under a Gaussian measure and a fixed positive definite output metric is studied. Here we consider labeled states, possibly different semidefinite forms, and a restriction to the declared space of directions. We do not transfer the approximation error estimate of that work to these conditions.

The generalized eigenvalues of the pair $(K,M)$ separate sensitivity from the scale of the direction under the chosen metric, but do not form a universal measure of importance. Under nonlinear alignment one should transport the family of interventions itself and its tangent directions. A zero differential response does not prove finite independence. For steering vectors in a language model, Venkatesh and Kurapath \cite[Appendices~B.2 and D.2, Formulas~(3)--(4), (45)--(46)]{p03b-venkatesh2026} consider invisible directions in the kernels of Jacobians and in their intersection over probes. In the linear approximation this is a particular case of the kernel criterion of the sensitivity form. A small effective rank does not imply a nonzero exact kernel, and equality of linear responses does not imply equality of finite interventions. Such conclusions are not assumed here.

Zhang and Wang~\cite[Sections~3.1--3.3, Assumption~1, Proposition~1, Appendix~D.1, Formula~(11)]{p03b-zhangwang2026patch} consider a scalar response to a finite replacement of an activation. Under additional control of the change of the Hessian along the segment, they single out a quadratic correction to the linear response and bound the remainder by a cubic term. This is a stronger smoothness for a different estimate. Here the first-order error is bounded in the norm of the ensemble response, and not the relative error of a scalar attribution.

In the work of Willoughby \cite[Section~2.3, Formula~(7), Appendix~A.5]{p03b-willoughby2026}, the finite measure of transmission of a counterfactual change through a set of heads and its first-order limit under fixed semantics of direct paths are also separated. The joint geometry of first-order contributions is used there to select a sparse interface, but preservation of the ranking under a complete intervention does not follow from the limit formula. Here, instead of the problem of selecting heads, we study the sensitivity form on the declared space of directions and a quantitative estimate of the remainder under the corresponding control of derivatives.

In the method of extracting algorithmic cores, Schiffman~\cite[Section~2, Appendix~A]{p03b-schiffman2026ace} applies the singular value decomposition of the product of the centered activation table and the transposed Jacobian matrix. The corresponding Gram matrix is a particular kind of quadratic sensitivity form, up to the relative projection, under equal weighting of observations. Sufficiency and necessity of the extracted core are verified there by experimental interventions; this does not replace the conditions of exact definability and transport of the relative form.

Dasgupta et al.~\cite[Section~3.2, Formulas~(2)--(3), Appendix~B]{p03b-dasgupta2026features} compare the covariances of differences for pairs that preserve and pairs that change the semantics by means of a generalized spectral problem. Such extraction of a subspace depends on the chosen pairs, on regularization, and on a local approximation. It is not identical to the exact factor of distinctions or to the invariance of a form on the declared probes.

\paragraph{Probabilistic transport.} For a probabilistic output, the role of the sensitivity form is played by the Fisher form, that is, the expectation of the product of score functions. If the observations of the outcome are nested, from a constant to the complete one, the Fisher form decomposes along the levels of this chain, and each level is transported by the actual transition.

\begin{definition}[Level-wise score functions]\label{p03b:b5:d-fisher}
Let $Q_z(y)>0$ be a finite law of class $C^1$ and let $C_j$ be nested observations, from a constant to the complete distinction of $y$. For a direction $v$ we introduce the score function (the logarithmic derivative) $s(v)=D_v\log Q_z(y)$, the conditional expectations $\Pi_j$ on $C_j$, and the forms
\[
 s_j(v)=(\Pi_j-\Pi_{j-1})s(v),\qquad
 I_j(v,w)=\mathbb E_Q[s_j(v)s_j(w)].
\]
Here
\begin{itemize}
 \item $Q_z(y)$ is the probability of the outcome $y$ at the state $z$, positive on all outcomes and continuously differentiable in~$z$;
 \item $C_j$ are observations of the outcome; each next one distinguishes at least as many outcomes as the previous one, the first is constant, and the last distinguishes all outcomes;
 \item $s(v)$ is the \emph{score function}, that is, the derivative of the logarithm of the probability of the outcome in the direction~$v$;
 \item $\Pi_j$ is the conditional expectation with respect to the observation $C_j$ under the law $Q_z$;
 \item $s_j(v)$ is the contribution of level~$j$, and $I_j$ is the \emph{Fisher form of level}~$j$;
 \item $DQ(C_j)$ is the differential in the state of the law of the observation~$C_j$.
\end{itemize}
\end{definition}

\begin{lemma}[Decomposition of the Fisher form and its transport]\label{p03b:l-fisher}
In the notation of Definition~\ref{p03b:b5:d-fisher} the following statements hold.
\begin{enumerate}
 \item The Fisher form decomposes as $\sum_j I_j$.
 \item The spaces on which the law of the observation $C_j$ does not change to first order are
 \[
  K_j=\ker DQ(C_j)=\ker\sum_{i\leq j}I_i.
 \]
 \item On $K_{j-1}/K_j$ the form $I_j$ is positive definite.
 \item Let the indices $U$ and $V$ indicate two boundaries on which the law and the forms are computed. For an actual transition $F$ satisfying $Q_z^U=Q_{F(z)}^V$ with the same observations we have
 \[
  I_j^U=DF_z^*I_j^V DF_z,\qquad
  K_j^U=DF_z^{-1}(K_j^V).
 \]
 \item Hence $[v]\mapsto[DF_zv]$ defines an injective isometric map of $K_{j-1}^U/K_j^U$ into $K_{j-1}^V/K_j^V$.
 \item This map is consistent with compositions, but need not be surjective.
\end{enumerate}
\end{lemma}
\begin{proof}
\textit{Item~1.} Differentiation of finite sums gives $D_v\log Q_z(C_j)=\Pi_js(v)$, and the normalization implies $\mathbb E_Qs(v)=0$. Differences of nested orthogonal projectors are mutually orthogonal, which gives the decomposition of the forms.

\textit{Items~2 and~3.} By item~1 the function $\Pi_js(v)$ is the sum of the contributions $s_i(v)$ for $i\leq j$, and its mean square equals $\sum_{i\leq j}I_i(v,v)$. Since the law is positive, $v\in\ker DQ(C_j)$ if and only if $\Pi_js(v)=0$, which gives item~2. If $v\in K_{j-1}$ and $I_j(v,v)=0$, then $v\in K_j$, which gives item~3.

\textit{Item~4.} The chain rule gives the pullback of the forms, and with it of the kernels.

\textit{Items~5 and~6.} The kernel of the induced map is zero by the preimage formula for $K_j$. Isometry follows from item~4, and consistency with compositions from the chain rule.
\end{proof}

Positivity of the law, a complete live boundary, and identical observations are essential conditions of the lemma. The pullback of the information metric belongs to the known apparatus of information geometry \cite[Definitions~4.4--4.5]{p03b-ay2017}; here it is applied to given structural observations.

Within-fiber variability measures how much the states of probes of one class of an independent factor differ. If a transition on such pairs dilates and contracts distances at most by given factors, the variability is transported with the corresponding factors.

\begin{definition}[Within-fiber variability]\label{p03b:b5:d-variability}
Let $W_j$ be the complete state on the $j$-th complete live boundary, regarded as a random variable under a declared probability measure on labels, and let $I$ be an independent factor of labels. The \emph{within-fiber variability} on this boundary is
\[
 V_j=\mathbb E\|W_j-\mathbb E[W_j\mid I]\|^2.
\]
A \emph{complete transition} is a map $T_j:W_j\to W_{j+1}$ of complete states of adjacent complete live boundaries.
\end{definition}

\begin{theorem}[Transport of within-fiber variability]\label{p03b:b5-4}
Let $T_j:W_j\to W_{j+1}$ be a complete transition, and let $I$ be an independent factor of labels. Let on all pairs of one $I$-class, with constants $m_j\geq0$,
\[
 m_j\|a-b\|\leq\|T_ja-T_jb\|\leq b_j\|a-b\|.
\]
\begin{enumerate}
 \item Then $m_j^2V_j\leq V_{j+1}\leq b_j^2V_j$.
 \item For positive $m_j$ we obtain for the early boundary $e$ and the late boundary $l$
 \[
  V_e\leq\frac{V_l}{(\prod_{j=e}^{l-1}m_j)^2}.
 \]
\end{enumerate}
\end{theorem}
\begin{proof}
\textit{Item~1.} The within-class variance equals half the mean square of the difference of two conditionally independent copies in the same class. We square the two-sided condition and average over these pairs.

\textit{Item~2.} Successive application of item~1 gives the product of constants.
\end{proof}

For $T=\operatorname{id}+H$ with $\operatorname{Lip}H\leq\rho<1$ one can take $m\geq1-\rho$. The representation of the variance through pairwise distances that is used here is standard; it is given in a more general Hilbert form by Dubey and M\"uller \cite[Section~2.1, Formula~(1)]{p03b-dubey2020}. Here it is applied conditionally on each class of the independent signature and to the actual transition. A single upper Lipschitz bound does not give a positive lower constant. In particular, small late variability does not prove early transport.

\begin{example}
Let $W_e=(u,v,uv)$, $T(x,y,z)=xy$ and $W_l=uv$. The later removal of the third interaction eliminates the response $wW_l$, whereas the early removal of the third coordinate leaves $u,v$ and allows recomputation of $uv$. All the maps are smooth, but the lower constant on the corresponding pairs equals zero.
\end{example}

A quantitative estimate of the mixed response in the sign case is given in Appendix~\ref{p03b:metric-proofs}.

For paraphrase pair sampling, Grant and Wang \cite[Proposition~3.1, Remarks~3.2--3.3, Appendix~A.5]{p03b-grant2026}, under common linear maps and identical transports, obtain the quadratic form of within-pair differences as a projection of the covariance of the differences. This is a special construction of observable variability; for unequal maps and transports the stated reduction fails in general. It does not establish a two-sided estimate of transport through an arbitrary actual operator, for which the corresponding constants are explicitly required above.

Szablewski and Masiak~\cite[Section~2, Formula~(1), Appendix~A]{p03b-szablewski2025transport} estimate the affine transport between early and late activations over pairs of states. The rank restriction of the trained operator and the estimate through canonical correlations after whitening refer to the quality of linear prediction. They do not establish a lower Lipschitz constant of the actual transition on all within-fiber pairs. In the present law such a constant is a separate hypothesis.

An intervention can be performed on an early boundary and transported through the subsequent transitions, or it can be performed immediately on a late boundary. To compare the results, the distance between states is measured by the observation of the actual suffix, and the discrepancy is split into local defects, one for each transition.

\begin{definition}[Observational distance and local transfer defect]\label{p03b:b5:d-transfer-defect}
Let $T_j:S_j\to S_{j+1}$ be complete transitions, and let $R_j=R_{j+1}\circ T_j$ be the observations of the actual suffix. Put
\[
 d_j(a,b)=d_Y(R_j(a),R_j(b)).
\]
Let $x_{j+1}=T_jx_j$, and let $A_j$ be declared admissible interventions (Definition~\ref{ltint:p00:f11}). Define the \emph{local transfer defects}
\[
 d_j^{\mathrm{tr}}=
 d_{j+1}(T_jA_jx_j,A_{j+1}T_jx_j).
\]
Here
\begin{itemize}
 \item $S_j$ is the space of complete states on boundary~$j$;
 \item the \emph{actual suffix} is the remaining part of the actual computation from boundary $j$ to the observable result, and $R_j$ is its observation as a function of the state on boundary~$j$;
 \item $d_Y$ is the metric on the space $Y$ of values of the observation;
 \item $d_j$ is the \emph{observational distance} on boundary~$j$;
 \item $x_j$ is the state of the trajectory on boundary~$j$, and $A_j$ is the intervention on this boundary.
\end{itemize}
The local transfer defect measures, in the observational distance, the mismatch of two ways around the square formed by the transition $T_j$ and the interventions $A_j$ and $A_{j+1}$. In meaning it is a commutativity defect (Definition~\ref{ltint:p00:src:a01:def:defect}) in which the role of the maps between computations is played by the interventions, and the difference is replaced by the observational distance.
\end{definition}

\begin{theorem}[Observational transport and diagram defect]\label{p03b:b5-5}
In the notation of Definition~\ref{p03b:b5:d-transfer-defect} the following statements hold.
\begin{enumerate}
 \item The transition $T_j$ induces an isometric embedding of the observational factors $S_j/E_{R_j}\to S_{j+1}/E_{R_{j+1}}$.
 \item For the early boundary $e$ and the late boundary $l$
 \[
  d_l(T_{l-1}\cdots T_eA_ex_e,A_lx_l)
  \leq\sum_{j=e}^{l-1}d_j^{\mathrm{tr}}.
 \]
 \item In particular, for zero local defects the early and late interventions have the same final observable result.
 \item When the entire diagram of transitions and interventions, including the metric $Y$, is aligned, the defects are preserved.
\end{enumerate}
\end{theorem}
\begin{proof}
\textit{Item~1.} By the definition of the distance, equality of the original observations is equivalent to equality of the corresponding subsequent observations, and the distances coincide. This gives the isometric embedding on the factor.

\textit{Items~2 and~3.} Put $y_j=T_{l-1}\cdots T_jA_jx_j$ for $j<l$ and $y_l=A_lx_l$. Then $d_l(y_j,y_{j+1})=d_j^{\mathrm{tr}}$ by the definition of the suffix observation. We apply the triangle inequality.

\textit{Item~4.} Consistent maps transport all points and observations simultaneously.
\end{proof}

If $r_j$ is an actual port and $R_{j+1}=g_j\circ r_j$ on the compared pairs with $\operatorname{Lip}g_j\leq L_j$, then $d_j^{\mathrm{tr}}$ is bounded by $L_j$ times the distance of the corresponding values of $r_j$. This is an estimate through the actual subsequent computation, and not through an arbitrary decoder.

Additive control of the composition defect is known in the theory of causal abstractions: Rischel and Weichwald \cite[Proposition~2.8, Lemma~2.10, Definition~2.11 and Proposition~2.12]{p03b-rischel2021} prove subadditivity of the error of transformations of finite stochastic models in the Jensen--Shannon metric. In Section~2.4 they separately note the necessity of controlling the dilation when metrics on state spaces are used. Here the distance is determined by a fixed actual suffix, so that its transport is isometric on the factor, whereas estimates through internal ports require separately established Lipschitz constants.

In the targeted causal reduction of Keki\'{c} et al.~\cite[Proposition~3.1, Appendix~B.1]{p03b-kekic2023}, a zero expected KL defect is equivalent to the exactness of the transformation for almost all interventions with respect to the chosen law; the defect is invariant under a consistent invertible reparameterization. Here a pointwise distance on a fixed suffix is used, without averaging over interventions, and the construction of a separate stochastic causal model is not required.

In the work of Beckers et al.~\cite[Definitions~3.1--3.2, Proposition~3.3]{p03b-beckers2020}, an approximate causal abstraction is measured by the maximal discrepancy over contexts and interventions after choosing the best surjective map of contexts; a zero defect corresponds to an exact abstraction. In contrast to this optimization between two models, the estimate given here refers to a fixed computational suffix and given local interventions.

In the applied work of Zhang et al.~\cite[Section~3.4, Formulas~(9)--(11)]{p03b-zhang2026trace}, a bound on the amplitude of the change of the input of the linear projections of keys and values gives a local estimate of their perturbation. The authors explicitly separate it from a guarantee on the deviation of the whole nonlinear trajectory. In the law stated above, an end-to-end estimate requires defects measured in the metric of the actual suffix, or control of the subsequent maps.

The physical defect of removal on linear tables and its relation to the finite mixed response are analyzed in detail in Appendix~\ref{p03b:metric-proofs}. None of these laws guarantees a small defect without checking the specific metric contract.

The obtained finite contrasts admit a local quantitative description if the complete response is differentiable on the established domain of admissible states. The quadratic sensitivity of an ensemble averages over contexts the square of the first-order response of the functional signature. Its trace on a subspace of admissible directions measures the total local sensitivity to changes in this subspace.

\begin{definition}[Quadratic sensitivity of an ensemble]\label{p03b:alg-D4}
Let $J_{f,x}$ be the complete differential of the declared functional signature in the context $x$ on one and the same finite-dimensional Euclidean space of admissible directions $E$ with a consistent physical metric. For a fixed measure of contexts $\mu$ and the existence of the stated expectations put
\begin{align}
 W_f&=\mathbb E_\mu[J_{f,x}^*J_{f,x}], &&\text{--- sensitivity operator},\\
 \langle u,W_fu\rangle&=\mathbb E_\mu\|J_{f,x}u\|^2, &&\text{--- its quadratic form},\\
 \omega_f(A)&=\operatorname{tr}(P_AW_f)
       =\mathbb E_\mu\|J_{f,x}P_A\|_F^2 , &&\text{--- sensitivity of the subspace}
 \label{p03b:alg-D5}
\end{align}
where
\begin{itemize}
 \item $J_{f,x}$ is the differential of the functional signature of the purpose~$f$, that is, of the observed complete response of the receiving operator of the functional ensemble (Definition~\ref{p03b:alg-ensemble}), in the admissible directions in the context~$x$;
 \item $E$ is the space of admissible directions of change, $u\in E$;
 \item $\mu$ is the measure on contexts;
 \item $P_A$ is the orthoprojector onto the admissible subspace $A\subseteq E$;
 \item $\|\cdot\|_F$ is the Frobenius norm.
\end{itemize}
For different physical formats the measures are defined separately, unless a common transport of directions and metrics has been established.
\end{definition}

The sensitivity of a sum of two subspaces is additive if the second subspace is replaced by its orthogonal remainder relative to the first. The following lemma records this rule.

\begin{lemma}[Sensitivity of a sum of subspaces]\label{p03b:l-trace}
Let $A$ and $B$ be admissible subspaces of~$E$.
\begin{enumerate}
 \item The operator $W_f$ is positive semidefinite, and equality~\eqref{p03b:alg-D5} holds.
 \item For two subspaces
 \[
  A+B=A\oplus (I-P_A)B,\qquad
  \omega_f(A+B)=\omega_f(A)+\omega_f((I-P_A)B).
 \]
 \item For orthogonal $A,B$ the ordinary additivity of the trace is obtained.
\end{enumerate}
\end{lemma}
\begin{proof}
\textit{Item~1.} The operator $W_f$ is the mean of the positive semidefinite operators $J_{f,x}^*J_{f,x}$, and equality~\eqref{p03b:alg-D5} follows from the cyclicity of the trace.

\textit{Item~2.} Each $b\in B$ decomposes into its projection onto $A$ and its orthogonal remainder; the projectors onto two orthogonal summands add.

\textit{Item~3.} For orthogonal subspaces $(I-P_A)B=B$.
\end{proof}

The orthogonal remainder here serves for counting the dimension and the trace in the common linear metric; its independent physical variability does not follow from the formula. The lemma does not assert additivity of the contributions of components of the computation to the complete nonlinear response: for a simultaneously admissible change
\[
 \langle u+v,W_f(u+v)\rangle
 =\langle u,W_fu\rangle+\langle v,W_fv\rangle
       +2\langle u,W_fv\rangle.
\]
The cross term may be negative even for orthogonal physical directions. Zero local sensitivity does not exclude a finite nonlinear effect. The differential with respect to an activation is also not identical to the gradient with respect to parameters; the relation is established by the chain rule for the actual composition.

For an admissible smooth segment the exact transport operator is given by Theorem~\ref{ltint:p00:f09}. For a mixed finite difference, Theorem~\ref{ltint:p00:src:a01:thm:mixed} is applicable under its conditions. The following estimate refers to the complete response, including those actual sections for which a separate contract is required. It decomposes the rate of change of the response into the part that does not change the chosen input reading and the part that this reading registers.

\begin{definition}[Admissible curve and input reading]\label{p03b:b5:d-path}
Let $G$ be the complete aggregate response of the actual receiving operator, and let $b$ be an independently established input reading chosen for estimating changes, not necessarily separating all classes. Let $w(\tau)$ be an admissible piecewise smooth curve with a consistent physical metric on the tangent spaces: this is one metric of the state space, inherited by the tangent spaces. On a smooth section put
\[
 J=Db(w)|_{T_w},\qquad V=DG(w)|_{T_w},
 \qquad P=\operatorname{proj}_{\ker J}.
\]
Here
\begin{itemize}
 \item $T_w$ is the tangent space of admissible changes at the point~$w$;
 \item $J$ is the differential of the input reading, and $V$ is the differential of the response along admissible directions;
 \item $P$ is the orthogonal projector onto the kernel of $J$, that is, onto the directions that do not change the input reading to first order;
 \item $J^+$ is the Moore--Penrose inverse in the given metrics~\cite{p03b-penrose1955}.
\end{itemize}
\end{definition}

\begin{theorem}[Estimate of the complete response along an admissible change]\label{p03b:alg-A2}
In the notation of Definition~\ref{p03b:b5:d-path} the following statements hold.
\begin{enumerate}
 \item For $v=w'(\tau)$ on a smooth section
 \begin{equation}\label{p03b:alg-A2-eq}
  \left\|\frac{dG(w)}{d\tau}\right\|
  \leq \|VP\|\|Pv\|+\|VJ^+\|\left\|\frac{db(w)}{d\tau}\right\|.
 \end{equation}
 \item Consider a chain of admissible smooth and finite comparisons from the base state $z^0$ to $z$ with preservation of the declared remaining independent data. Denote by $\mathcal B(z,z^0)$ the sum of the integrals of the right-hand side of~\eqref{p03b:alg-A2-eq} over the smooth sections and the established bounds of the finite transitions. Then
 \begin{equation}\label{p03b:alg-A3}
  \|G(z)-G(z^0)\|\leq\mathcal B(z,z^0).
 \end{equation}
 \item If $b$ is constant along a smooth section, only the following contribution remains on it: $\int\|DG(w)P(w)\|\|w'(\tau)\|\,d\tau$.
\end{enumerate}
\end{theorem}
\begin{proof}
\textit{Item~1.} From $J^+J=I-P$ it follows that $v=Pv+J^+Jv$. We apply $V$, the chain rule, and the triangle inequality.

\textit{Item~2.} Integration over admissible sections and summation of the finite bounds give~\eqref{p03b:alg-A3}.

\textit{Item~3.} For constant $b$ the derivative $db(w)/d\tau$ equals zero, and the second summand in~\eqref{p03b:alg-A2-eq} vanishes.
\end{proof}

\begin{corollary}\label{p03b:b5:c-reaction}
In the notation of Theorem~\ref{p03b:alg-A2} the following statements hold.
\begin{enumerate}
 \item If $VP=0$ on a connected admissible class of constant $b$ with such paths, the response on this class is constant regardless of the physical spread of representatives.
 \item For a fixed independent target $P^0$ and a base error $\|G(z^0)-P^0\|\leq e^0$
 \begin{equation}\label{p03b:alg-A5}
  \|G(z)-P^0\|\leq e^0+\mathcal B(z,z^0).
 \end{equation}
\end{enumerate}
\end{corollary}
\begin{proof}
\textit{Item~1.} By item~3 of Theorem~\ref{p03b:alg-A2}, for $VP=0$ the estimate $\mathcal B(z,z^0)$ equals zero for any two points of the class connected by an admissible path.

\textit{Item~2.} It suffices to apply the triangle inequality and~\eqref{p03b:alg-A3}.
\end{proof}

For different connected components of the admissible class, separate supports or admissible finite comparisons are needed. For variable rank the pointwise estimate is preserved, but an integrable bound requires control of the actual norms. This is a conditional estimate of the complete response, and not a statement about invariance of physical coordinates. A straight segment between two states is not declared admissible without a physical contract; the statuses are checked separately. In the subsequent chapters the natural supports and targets will be given independently of the reader being verified.

\subsection{Extension of Factor Systems and Consistent Interventions}\label{p03b:b6}

In this subsection the domain of probes is extended by modified states. First the extension of a factor to the extended domain is defined (Definition~\ref{p03b:d-extension}), and Theorem~\ref{p03b:b6-1} gives a criterion for its existence. Then the natural domain and the natural remainder are introduced (Definition~\ref{p03b:d-residual}); Theorem~\ref{p03b:b6-2} clarifies when the response on modified states is determined by natural values. After that removal and mixed contrasts are considered (Definition~\ref{p03b:d-ablation} and Theorem~\ref{p03b:b6-3}), the relative transport norm of the response (Definition~\ref{p03b:d-transport} and Theorem~\ref{p03b:b6-4}), and mixed responses under early and late removal (Definition~\ref{p03b:b6:d-mixed} and Theorem~\ref{p03b:b6-5}).

Until now the domain of probes was fixed. In the study of interventions (Definition~\ref{ltint:p00:f11}) it is extended, and the question arises which of the naturally observed distinctions determine the response (Definition~\ref{p03b:d-probes}) on new states. The extension itself is not regarded as proof of the admissibility of a physical intervention. In the theory of causal abstraction, naturally realized values, alignments, and specially specified interventions are already distinguished \cite[Sections~2.3, 2.5, Definition~44 and Remark~47]{p03b-geiger2025}. Here we study factor extensions on a declared domain and their consistency with actual partial operations, and not the construction of a causal abstraction as such. In this subsection the domain of modified states, the observations, the actual operations, and the required distinctions are specified explicitly.

The original notion of exact transformation of structural models of Rubenstein et al.~\cite[Definition~3, Lemma~5, Theorem~6]{p03b-rubenstein2017} requires coincidence of the induced distributions under consistent interventions and an order-preserving surjective correspondence of interventions. This ensures compositional consistency at the level of distributions, but does not determine the extension of the equality relation of labeled states when the domain of probes is enlarged.

Beckers and Halpern \cite[Theorems~3.8--3.9, Definitions~3.12--3.14]{p03b-beckers2019} strengthen exact transformation to consistency over all contexts and admissible interventions; the correspondence of interventions under abstraction is determined by the map of states. Strong abstraction additionally requires coverage of all interventions of the upper level. Here we study the extension of given factor relations on a declared domain, without requiring the construction of a second structural model or coverage of all its interventions.

A close problem of constructing consistent causal models is studied in the works of Zhu et al.~\cite[Theorems~2--4]{p03b-zhu2026cca} and Massidda et al.~\cite[Definition~10, Theorem~17]{p03b-massidda2026mise}. In the first work the ambiguity of the realization of macro-interventions is removed by a condition of preserving an additional variable, under the premises of Definitions~3--4 and Theorems~2--4; the corresponding existence conditions should not be transferred to arbitrary physical records. In the second, inclusion-minimal extensions of the set of abstract variables are constructed that ensure causal sufficiency in linear structural models with additive noise. Here the extension problem is different: for fixed types, observations, and partial operations, one must preserve the previous classes on the extended domain. We do not construct new causal variables and do not assert the existence of physical realizations of an arbitrary intervention. For constructive causal abstractions with fixed blocks of variables, a classification of all recodings that preserve each such abstraction under the transport of interventions is also known \cite[Definitions~1--4, Theorem~1]{p03b-zaghw2026}. This result refers to interventions in whole blocks and does not replace the criterion of commutation of projective removal on a labeled ensemble.

Let an observation be given on an old domain of probes, and then new probes are added to it, for example states modified by an intervention. To extend the observation means to specify it on the extended domain so that the old classes do not change, and the new value is computed from the actual observation on the extended domain. This notion shows which of the earlier distinctions are preserved under interventions.

\begin{definition}[Extension of a factor]\label{p03b:d-extension}
Let $D\subseteq D^*$ be domains of probes, $J$ an observation on~$D$, and $R^*$ an observation on~$D^*$.
\begin{enumerate}
 \item An \emph{extension} of the factor~$J$ to~$D^*$ is an observation $J^*$ on~$D^*$ that is accessible through~$R^*$ in the sense of Definition~\ref{p03b:d-carrier}, that is, $J^*=j\circ R^*$ for some map~$j$, and that preserves the old equivalence relation: the restriction of $E_{J^*}$ to $D\times D$ equals~$E_J$.
 \item If a target signature $P^*$ is given on~$D^*$, the extension is additionally required to be sufficient for~$P^*$ in the sense of Definition~\ref{p03b:d-carrier}, that is, to determine~$P^*$.
 \item $\widetilde E_J$ denotes the old relation on~$D$ supplemented by the diagonal on the new points $D^*\setminus D$.
 \item A \emph{coarsening} of an equivalence relation is any equivalence relation that contains it.
 \item An extension is called \emph{most distinguishing} if its equality relation is contained in the equality relation of any other extension, and \emph{coarsest} if its equality relation is not strictly contained in the equality relation of any other extension.
\end{enumerate}
\end{definition}

\begin{example}
Let $D=\{1,2\}$, $D^*=\{1,2,3\}$ and $J(1)\ne J(2)$. If $R^*(1)=x$ and $R^*(2)=R^*(3)=y$, then every observation accessible through~$R^*$ takes on probe~$3$ the same value as on probe~$2$; therefore the extension exists, is unique, and has the classes $\{1\}$ and $\{2,3\}$. If, however, $R^*(1)=R^*(2)$, then there is no extension: every observation accessible through~$R^*$ merges the probes $1$ and~$2$, which $J$ distinguishes.
\end{example}

\begin{theorem}[Extension of factor systems]\label{p03b:b6-1}
Let $D\subseteq D^*$, let $J$ be an observation on $D$, and let $R^*$ be an observation on $D^*$.
\begin{enumerate}
 \item An extension $J^*$ that is accessible through $R^*$ and preserves the old equivalence relation exists if and only if
 \[
  E_{R^*}|_{D\times D}\subseteq E_J.
 \]
 \item If, in addition, a target signature $P^*$ is given that $J^*$ must determine, the necessary and sufficient conditions have the form
 \[
  E_{R^*}\subseteq E_{P^*},\qquad
  E_{R^*}|_{D\times D}\subseteq E_J
  \subseteq E_{P^*}|_{D\times D}.
 \]
 \item The most distinguishing extension is unique up to equivalence of factors, and its equality relation equals
 \[
  E_{\min}=E_{R^*}\vee\widetilde E_J.
 \]
 \item All extensions are given by coarsenings of this relation that do not merge distinct old classes and do not go beyond $E_{P^*}$, if it is given.
 \item The coarsest extension need not be unique.
 \item For a finite many-sorted system with given actual partial operations there exists an algorithm for obtaining the most distinguishing compatible extension or detecting the impossibility of an extension. The algorithm closes the initial relations under the results of the operations on equivalent admissible inputs. The following are checked: preservation of the old classes, of the target distinctions, and of the forbidden identifications, and, in the strong variant of descent (Definition~\ref{p03b:d-descent}), also coincidence of definedness on equivalent compatible tuples. In the weak variant only pairs of defined inputs are considered.
 \item If a contradiction is detected, no admissible coarsening removes it.
\end{enumerate}
\end{theorem}

The proof, the finite count of extensions, and the closure procedure are given in Appendix~\ref{p03b:extension-proofs}.

The closure procedure uses the known apparatus of generated congruences \cite[Section~1.4, Lemma~1.11 and Proposition~1.16]{burmeister1993}. In particular, Burmeister and Wojdy{\l}o consider a closed congruence in unary partial algebras and the condition of coincidence of domains of definition of terms \cite[Lemmas~1--3]{p03b-burmeisterwojdylo1992}; algorithms for the closure of congruences on terms are considered in \cite[Section~1]{p03b-nieuwenhuisoliveras2005}. In the present setting, the given observations, the prohibitions on merging old classes, and the comparison of only declared compatible tuples are taken into account separately.

The conditions of Theorem~\ref{p03b:b6-1} refer to the declared domain $D^*$ and the declared operations. They do not construct new physical operations and do not promise a regular representative on an arbitrary domain.

Under an intervention the response is computed on modified states that are not among the natural ones. The values of a function on natural states do not always determine its values on modified states. This uncertainty is measured by the natural remainder: the space of functions equal to zero on the natural states, taken modulo the functions equal to zero on the whole extended domain.

\begin{definition}[Natural domain and natural remainder]\label{p03b:d-residual}
Let $\mathcal A$ be a unital algebra of functions on the state space~$X$.
\begin{itemize}
 \item The \emph{natural domain} is the set $N\subseteq X$ of states that arise in the computation without intervention; $I\subseteq X$ denotes the set of admissible modified states.
 \item For a set $E\subseteq X$, $J_E$ denotes the ideal of functions from~$\mathcal A$ that are equal to zero on~$E$.
 \item The \emph{natural table} of a function from~$\mathcal A$ is its class in $\mathcal A/J_N$, that is, the set of its values on~$N$.
 \item The \emph{natural remainder} is the space $J_N/J_{N\cup I}$.
 \item A \emph{linear response on} $N\cup I$ is a linear map defined on $\mathcal A/J_{N\cup I}$, that is, a linear function of the values of a function on $N\cup I$. A linear response is \emph{determined by the natural table} if it factors through the transition $\mathcal A/J_{N\cup I}\to\mathcal A/J_N$.
\end{itemize}
\end{definition}

\begin{theorem}[Natural remainder and definability of the response]\label{p03b:b6-2}
Let $\mathcal A$, $N$ and $I$ be as in Definition~\ref{p03b:d-residual}.
\begin{enumerate}
 \item There is an exact sequence
 \[
  0\longrightarrow J_N/J_{N\cup I}
  \longrightarrow\mathcal A/J_{N\cup I}
  \longrightarrow\mathcal A/J_N\longrightarrow0.
 \]
 \item A linear response on $N\cup I$ is determined by the natural table if and only if it annihilates $J_N/J_{N\cup I}$.
 \item For finite sets of distinct points of a real space, if the algebra contains the polynomials, the natural remainder is isomorphic to $\mathbb R^{I\setminus N}$.
 \item In particular, a finite linear combination of values is determined by the natural table if and only if the total coefficient of each point outside $N$ equals zero.
 \item Let $Y$ be the matrix of natural functions, and $C$ the matrix of responses of the same physical components on modified probes; the rows of both matrices correspond to physical components. The value $w^\top C$ for a given function $f=w^\top Y$ does not depend on the choice of $w$ if and only if
 \[
  \ker Y^\top\subseteq\ker C^\top
  \quad\Longleftrightarrow\quad
  \operatorname{col} C\subseteq\operatorname{col} Y.
 \]
 \item In this case a unique linear map $\operatorname{row}Y\to\operatorname{row}C$ is defined that is consistent with invertible replacements of physical coordinates.
\end{enumerate}
\end{theorem}
\begin{proof}
\textit{Item~1.} The sequence is obtained from the inclusion of ideals $J_{N\cup I}\subseteq J_N$; its kernel in the middle term is the first nonzero term.

\textit{Item~2.} The criterion for the response is the condition of its factorization through the last nonzero term.

\textit{Items~3 and~4.} The finite description follows from interpolation at distinct points; details are given in Appendix~\ref{p03b:extension-proofs}.

\textit{Item~5.} Two representatives of the same $f$ differ by a vector from $\ker Y^\top$. Independence of the response is equivalent to this kernel being annihilated by the matrix $C^\top$. Passing to orthogonal complements gives the condition on the column spaces.

\textit{Item~6.} Correctness of the map $w^\top Y\mapsto w^\top C$ is the statement of item~5. For $Y'=AY$, $C'=AC$ and $w'=A^{-\top}w$ both tables of values are preserved.
\end{proof}

\begin{example}
The functions $z$ and $z+z(z-1)$ coincide on $N=\{0,1\}$ but do not coincide at $z=1/2$. They can be regarded as different linear readings of the two-component table $(z,z(z-1))$. Therefore natural equivalence of readings does not prove equivalence of the response.
\end{example}

Under a consistent transport of the algebra, the domains $N,I$, and the observations, the pullback of functions aligns the whole exact sequence. For a narrower class of physically realizable functions, the annihilation condition should be applied to its own natural remainder, and not automatically to all functions of the algebra.

Kadu et al.~\cite[Definition~1, Theorem~2, Proposition~3 and Appendix~B, Proposition~5]{p03b-kadu2026} define the space of indistinguishable hypotheses as the kernel of the restriction to the set of states reachable by a given family of interventions. For special polynomial hypotheses they compute the vanishing ideals and the degrees of the first invisible interactions. The mathematical basis of this observation coincides with the basis of the natural remainder. Here the natural and the extended domains are compared by means of an exact sequence, and the definability of a specific linear response is expressed by the annihilation of the remainder. The degrees computed in the cited work refer to its special slices and are not transferred automatically to an arbitrary class of functions.

Massidda et al.~\cite[Section~5.3, Definition~11, Example~3, Appendix~A.4]{p03b-massidda2023soft} show why consistency only on the images of structural equations may fail to determine the transport of a soft intervention: different functions coincide on the attained values of the parents. To remove the ambiguity they require consistency on all endogenous and exogenous states and surjectivity of the corresponding maps. Here consistency on the whole space is not postulated: the natural remainder gives an exact criterion for whether a specific linear response is determined on the declared additional probes.

Xia and Bareinboim \cite[Definition~6, Algorithm~1, Theorem~1, Appendix~A.4]{p03b-xia2025lossy} consider the loss of information under coarsening of causal states: the ambiguity is removed by additional exogenous variables and a given distribution of low-level realizations of the intervention. Their construction preserves the corresponding probabilistic queries under the stated choice of distributions. Here a different question is considered: whether a given linear response is determined by the natural values without adding a law of choice of extensions.

Yu and Wang~\cite[Section Methods, subsection Identifiability statements and their scope, Definitions~1--3 and Propositions~1--2]{p03b-yu2026response} consider the identifiability of a counterfactual response from partial observation of physical states. For noiseless linear maps their criterion has the form of inclusion of the kernel of the observation in the kernel of the response; in the general setting, half the diameter of the responses on compatible states gives a lower bound for the deterministic minimax error. Here a linear response on a class of functions is factored through their natural restriction, and not a given map of physical states through a sensor observation. The same linear criterion of inclusion of row spaces is known as the rank condition of functional observability in linear dynamical systems \cite[Equation~(3)]{p03b-montanari2022}; the additional conditions for constructing an observer in that work refer to the dynamics, and not to the present table of responses.

Gonzalez-Soto~\cite[Definitions~5--6, Theorem~1, Corollaries~2--3, Proposition~1]{p03b-gonzalez2026offline} constructs different causal models with the same observational law of transitions and different interventional responses. This example refers to the uncertainty of the choice of a model from observations. In the present statement the graph and the admissible class of functions are declared in advance, and the annihilation of a specific natural remainder is checked; the unknown causal graph is not recovered from data.

In the empirical work of Che and Li \cite[Section~4.1, Section~6]{p03b-che2026}, the action of a feature is checked separately by substitution of its natural values, removal, and restoration after an early intervention. These estimates depend on the chosen point, the recording rule, and the family of probes. They do not determine the response on all extended states; precisely this distinction is expressed by the stated criterion of annihilation of the natural remainder.

An information bound for the removal of a feature in a probabilistic setting is established by Basu Roy Chowdhury et al.~\cite[Lemma~3.3, Appendix~A.2]{p03b-chowdhury2025}: under a Markov condition and complete elimination of the mutual information with the feature, the information about the original representation that is retained is bounded by its conditional entropy given the feature, and equality requires recovery of the original representation from the result and the feature. Such a bound does not establish commutation of the removal operator on a fixed labeled ensemble; this question is resolved separately below.

Guerner et al.~\cite[Sections~3.4--3.5, Definitions~3.1--3.4]{p03b-guerner2025} separately measure the removal of information about a feature, its concentration in the removed subspace, and the preservation of the remaining predictive information relative to the counterfactual law. These criteria refer to the quality of the chosen projector, whereas below we check its algebraic compatibility with the declared supports and transformations independently of the probabilistic law.

Zhang et al.~\cite[Theorems~4.1--4.2, Appendix~A.3]{p03b-zhang2026double} obtain exact preservation of selected directions under a change of a linear operator and an error estimate on the preserved vectors under truncation of the singular value decomposition. This is a construction of a weight change for a chosen table of directions; it does not establish the universal commutation of projective removal with the transformation of the state that is considered below.

The basic alignment of interventions and the transport of projections are given by Definition~\ref{ltint:p00:f12} and Propositions~\ref{ltint:p00:src:a09:prop:composition}, \ref{ltint:p00:src:a09:prop:ablation}. Below we check when removal preserves the operational structure.

Removal of a direction is a common intervention: from the states, their component along a chosen direction is subtracted. Here removal is specified at once on the whole labeled ensemble: the right projector acts in the space of functions on labels, and the support functions are preserved. A family of partial removals of several directions and its mixed contrasts make it possible to distinguish the joint action of the removals from the sum of their separate actions.

\begin{definition}[Removal and mixed contrasts]\label{p03b:d-ablation}
Let $X$ be the table of states on a finite labeled ensemble, each row of which is a function on labels (cf.~Definition~\ref{p03b:d-metric}), $D_0$ the space of support functions containing the constant, and $P$ the orthogonal projector onto some subspace of $D_0^\perp$, not necessarily onto the whole of $D_0^\perp$.
\begin{enumerate}
 \item \emph{Removal} is the passage from the table $X$ to the table $X(1-P)$. If $P$ has rank one and projects onto the line spanned by a function~$f$, the removal is called \emph{rank-one removal along}~$f$.
 \item Let a state be written as $(a,z)$, where $a$ are supports and $z$ are modifiable components. The \emph{dictionary of supports} is a finite set of functions $h(a)$ including the constant and the coordinates of $a$; $D_X$ denotes the space of its rows on a given finite list of states.
 \item Let $P_1,\ldots,P_m$ be pairwise orthogonal projectors in $D_0^\perp$. A \emph{family of partial removals} is the family of tables
 \[
  X(t)=X\left(1+\sum_{i=1}^m(t_i-1)P_i\right).
 \]
 For admissible parameters, $Y(t)$ denotes the actual observation after the same subsequent computation.
 \item For $S\subseteq\{1,\ldots,m\}$ the \emph{mixed contrast} of order $|S|$ is
 \[
  C_S(t_S)=\sum_{T\subseteq S}(-1)^{|S|-|T|}Y(t_T,1).
 \]
 Here the arguments outside $T$ equal one.
\end{enumerate}
\end{definition}

For $t_i=1$ the removal of the $i$-th direction is absent, and for $t_i=0$ it is complete. A mixed contrast of order one is the change of the observation under one partial removal, and a contrast of order two is the four-point difference of two removals.

\begin{theorem}[Consistent removal and mixed contrasts]\label{p03b:b6-3}
Let $X$, $D_0$ and $P$ be as in Definition~\ref{p03b:d-ablation}.
\begin{enumerate}
 \item If $B$ is a space of functions and $P(B)\subseteq B$, then
 \[
  (1-P)B=B\cap\ker P.
 \]
 \item Under an alignment $X'=AX+S$, where $A$ is invertible, the rows $S$ belong to $D_0$, and the same map acts on the modified domain with unchanged supports, removal commutes with the alignment.
 \item A continuous bijection $g$ of the complete state space commutes with all rank-one removals along $f\perp D_X$ on all finite lists of states if and only if
 \[
  g(a,z)=Jz+Ch(a)
 \]
 with one injective linear $J$ and one linear map $C$.
 \item For admissible parameters there is a unique decomposition
 \[
  Y(t)=\sum_{S\subseteq\{1,\ldots,m\}}C_S(t_S),
  \qquad C_S(t_S)=0\ \text{for }t_i=1,\ i\in S.
 \]
 \item An affine observable response has zero mixed contrasts of orders at least two.
 \item The contrasts are preserved under alignment of the whole family and of the common observation, or are transported by a linear output map.
 \item In particular, the form $g(a,z)=Jz+Ch(a)$ is sufficient for alignment of the whole family $X(t)$.
\end{enumerate}
\end{theorem}
\begin{proof}
\textit{Item~1.} The equality follows from idempotence and the preservation of $B$ by the projector; the reverse inclusion is obtained by applying $1-P$ to the elements of $B\cap\ker P$.

\textit{Item~2.} For affine alignment, $S(1-P)=S$ is used.

\textit{Item~3.} The proof of the converse compatibility criterion is given in Appendix~\ref{p03b:intervention-proofs}.

\textit{Item~4.} The formula for the mixed contrast of Definition~\ref{p03b:d-ablation} and the decomposition of item~4 are M\"obius inversion on the lattice of subsets \cite{p03b-rota1964}. The coefficient of $Y(t_T,1)$ in the sum over all $S$ equals $\sum_{S\supseteq T}(-1)^{|S|-|T|}$, that is, zero except for the full $T$. If one argument equals one, the terms cancel in pairs. Uniqueness follows by induction on the number of non-unit arguments.

\textit{Item~5.} If the response is affine, that is, $Y(t)=c_0+\sum_i(t_i-1)c_i$, then the value $Y(t_T,1)$ is the sum of $c_0$ and the summands with indices $i\in T$. For $|S|\geq2$ the alternating sum in the definition of $C_S$ cancels each of them.

\textit{Item~6.} Alignment of the whole family and of the common observation does not change the values $Y(t_T,1)$, and a linear output map transports the formula for $C_S$, which is linear in these values.

\textit{Item~7.} The table of support functions is annihilated by each $P_i$, and the common linear map $J$ commutes with the right-hand factors on the labels.
\end{proof}

The criterion of item~3 is a criterion of universal compatibility with the given dictionary, and not a classification of the symmetries of an arbitrary architecture. The converse inference to item~5 means the absence of mixed interaction only on the given family of interventions.

The scalar case of the argument on affinity under commutation with averaging occurs in Gon\c{c}alves~\cite[Section~2, Theorem~1 and its proof]{p03b-goncalves2026boxcox}: two-point distributions lead to Jensen's equality. In the criterion above, a vector transformation with an arbitrary finite dictionary of supports is considered; in addition, the commonality of the linear part for different values of the supports and the linear dependence of the shift on the dictionary are established.

The decomposition of a response relative to a base value of the parameters is a known decomposition with a fixed point (anchored decomposition): Kuo et al. \cite[Theorem~2.1, Example~2.3]{p03b-kuo2010} give its explicit formula and uniqueness in a more general apparatus of commuting projectors. For a vector response this result is applied coordinatewise. Here the parameters specify the declared consistent interventions; the decomposition itself is not a criterion of their physical realizability.

Without the condition $P(B)\subseteq B$ the equality of item~1 of Theorem~\ref{p03b:b6-3} is false: the projection of a diagonal line onto one coordinate axis creates a different line.

Removal is an operation on an ensemble; its realizability as an intervention on separate states requires a separate contract (Definition~\ref{p03b:d-contract}). In particular, it should not be identified with LEACE \cite[Section~4, Theorems~4.1--4.3]{p03b-belrose2023}: there the optimal affine map acts on separate vectors and annihilates a given cross-covariance, whereas here a right projector acts in the space of labeled functions. The optimality of LEACE cannot be transferred to this contract, or conversely, without additional proof. Even a zero linear remainder does not prove the removal of all nonlinear functions.

The dependence of the results of successive removal of directions on the choice of coordinates is studied in detail by Jin et al. \cite[Proposition~2, Theorems~1--2]{p03b-jin2026}: the number of removals and the total rank may change under an invertible recoding, and consistency of the trajectory requires transport of the metric and of the procedure for choosing directions. In contrast to this approach to the removal of directions in the feature space, here the projector on the space of labeled functions is fixed, and the consistency of the declared intervention itself is studied. If the output is changed by a nonlinear recoding, ordinary differences need not be preserved. The common observations are compared, and not arbitrary coordinate differences.

Nonlinear feature removal of Simai et al. \cite[Theorem~1, Proposition~1, Appendix~A.2--A.3]{p03b-simai2026} is constructed for a different setting: under independence of latent factors, injective generation of observations, exact reconstruction, and independence of the code from the factor being removed, preservation of information is established; the approximate result uses a Lipschitz left inverse map. This is a probabilistic contract of encoding and reconstruction, and not a criterion for the commutation of a fixed ensemble intervention with an alignment. Such independence does not follow from the projection equalities above.

If the response is read off through an actual port with a metric, its spread on modified probes can be estimated through the distances from their port values to the natural values. For this purpose serves the transport norm of the measure of modified probes relative to the natural set: it measures how far the mass of this measure has to be transported if transport inside the natural set costs nothing.

\begin{definition}[Relative transport norm]\label{p03b:d-transport}
Let $G=g\circ r$ be the actual subsequent computation through a declared actual port $r$ (Definition~\ref{p03b:d-probes}) with a metric $d$ on its image; the map $g$ acts on the values of the port. Let $N$ be a finite nonempty set of natural values of the port.
\begin{enumerate}
 \item The \emph{signed measure of modified probes} is the measure
 \[
  \nu=\sum_i c_i\delta_{r(x_i^-)},\qquad \sum_i c_i=0,
 \]
 where $x_i^-$ are the modified probes and $c_i$ are their coefficients. Coinciding images of probes are merged with summation of coefficients.
 \item For a measure $\omega$ of zero mass, $\|\omega\|_d$ denotes the minimal cost of transporting $\omega^+$ to $\omega^-$ with the price $d$, where $\omega^+$ and $\omega^-$ are the positive and negative parts of~$\omega$. $\|\nu\|_{\mathrm{TV}}$ denotes the sum of the absolute values of the atomic masses of~$\nu$.
 \item Collapse $N$ to a single point $*$ on the finite metric set of all values under consideration, and denote the quotient map by $c$. For points outside $N$ put
 \[
  d_N(c(x),c(y))=\min\{d(x,y),d(x,N)+d(y,N)\},\qquad
  d_N(c(x),*)=d(x,N).
 \]
 \item The \emph{relative transport norm} of the measure~$\nu$ is the quantity $\mathcal D_N(\nu)$ equal to the cost $\|c_*\nu\|_{d_N}$ of transporting the image of~$\nu$ in the metric~$d_N$.
\end{enumerate}
\end{definition}

\begin{example}
Let $n\in N$, $y\notin N$ and $\nu=\delta_y-\delta_n$. Then $c_*\nu=\delta_{c(y)}-\delta_*$, and transporting a unit mass from $c(y)$ to $*$ costs $d_N(c(y),*)=d(y,N)$. Hence $\mathcal D_N(\nu)=d(y,N)$: the relative norm equals the distance of the modified value to the natural set, and not to a chosen natural point~$n$.
\end{example}

\begin{theorem}[Relative transport norm of the response]\label{p03b:b6-4}
Let $G=g\circ r$, $N$, $\nu$ and $\mathcal D_N$ be as in Definition~\ref{p03b:d-transport}.
\begin{enumerate}
 \item Let $g$ have Lipschitz constant $L$, let the natural values $t(n)$ satisfy $|g(n)-t(n)|\leq e_n$, and let $\sigma$ be an arbitrary measure of zero mass on $N$. Then
 \[
  \left|\int g\,d\nu-\int t\,d\sigma\right|
  \leq L\|\nu-\sigma\|_d+\sum_{n\in N}|\sigma(n)|e_n.
 \]
 For bounded admissible pairs the existence of a corresponding transport plan is required.
 \item The relative transport norm admits the dual representation
 \[
  \mathcal D_N(\nu):=\|c_*\nu\|_{d_N}
  =\sup_{\substack{f|_N=0\\ \operatorname{Lip}_d f\leq1}}
        \left|\int f\,d\nu\right|.
 \]
 \item This norm equals zero if and only if the total mass of each atom outside $N$ equals zero.
 \item For two $L$-Lipschitz extensions of one natural observation from the set $N$, the difference of responses is bounded by $2L\mathcal D_N(\nu)$. For a constant natural table this estimate is sharp in the class of all Lipschitz extensions.
 \item If $g,g_0$ have constants $L,L_0$ and $|g-g_0|\leq e$ on $N$, then
 \[
  \left|\int(g-g_0)\,d\nu\right|
  \leq (L+L_0)\mathcal D_N(\nu)+e\|\nu\|_{\mathrm{TV}}.
 \]
\end{enumerate}
\end{theorem}

The proof uses the finite Kantorovich--Rubinstein transport duality \cite{p03b-panaretos2019}; the passage to the relative norm, the proof of sharpness, and a geometric counterexample are given in Appendix~\ref{p03b:transport-proofs}.

The relative metric itself and its transport duality are known: Bubenik and Elchesen \cite[Lemma~3.17]{p03b-bubenik2022} define the stated quotient metric, and in the work \cite[Formula~(6.1), Lemma~6.2, Theorem~7.6 and Proposition~7.13 of version~3]{p03b-bubenik2026} they construct the relative Kantorovich--Rubinstein norm and prove duality for a more general class of metric pairs and measures. On a finite quotient, the norm considered here coincides with their relative norm: a measure outside the natural set defines a relative measure, and functions vanishing on the natural set define its dual norm. Here this known apparatus is applied to the definability and estimates of the response of an actual port under interventions.

If this estimate is used as an independent criterion, the actual port $r$ and its metric are fixed before the computation of the target effect; they must not be chosen according to a response already found. For $\nu=0$ the response equals zero without the assumption of Lipschitz continuity. For a nonconstant natural table the estimate $2L\mathcal D_N(\nu)$ is not necessarily sharp. If the response $g_0$ is unknown, the last estimate by itself does not determine the response $g$. The norm refers to the chosen actual port and its metric. Under their consistent transport it is preserved. Sharpness in the class of all Lipschitz functions does not mean attainability of the extremum in a fixed neural network architecture.

Erramilli \cite[Formulas~(3)--(6), (12), Appendices~D--F]{p03b-erramilli2026} considers the measurement of local and finite effects by means of a given set of interventions. When the first derivatives vanish, the mixed derivative may be nonzero, and recovery of pairwise effects requires sufficiently informative probes in an extended measurement space. His setting refers to the recovery of response coefficients in a chosen basis; below, two placements of a given intervention in an actual computational chain are compared, and a term of the transfer defect is additionally derived. Local curvature by itself does not determine the finite response at an arbitrary scale.

In particular, the method of Integrated Hessians of Janizek et al.~\cite[Formulas~(2)--(4), (7)--(12), Appendix~A]{p03b-janizek2021} uses a weighted integral of mixed derivatives along a segment from a base state for distributing the finite change of a scalar output among features. Below, a different quantity is considered: the rectangular contrast of two given interventions and its change under transport of one of them through actual operations. The axiom of completeness of the distribution of the change of output is not a statement about such a transport.

The four-point contrast on a common boundary is used by Vaidyanathan et al.~\cite[Proposition~3.1, Theorems~3.2, 4.1, Appendix~A]{p03b-vaidyanathan2026} to separate the interaction of a component with bypass branches from its individual mediated effect. Its mixed quadratic term is obtained from the Taylor expansion, and the group contrasts from M\"obius inversion. Baligar~\cite[Sections~1--2, Appendix~B.1]{p03b-baligar2026} and Ji et al.~\cite[Appendix~B.4, Formula~(38)]{p03b-ji2026} write the exact integral expression of the same finite contrast through the mixed derivative on the rectangle of interventions. The closeness of the local derivative to the finite effect requires control of its variation on the whole rectangle. In contrast to these estimates for a given joint intervention, below we compare two different positions of the first removal in an actual chain and take into account the change of the direction of the second removal after transport.

The transport of infinitesimal perturbations through computational depth is also considered by Olivieri and P\'erez Rodr\'iguez~\cite[Section~IV.2--3, Formulas~(14)--(18)]{p03b-olivieri2026field} by means of the response function of a continuous model. Below, the transport of a tangent direction is determined by the derivatives of the actual discrete operations; the comparison includes the dependence of the late removal on the transported state, and not only the propagation of a given perturbation.

Two removals can be performed on one late table, or the first direction can be removed earlier, on an early table, and the second later. The mixed response, that is, the four-point contrast of two removals, shows whether they act jointly differently than separately. To compare two placements of the first removal, its direction is transported along the actual operations by their derivatives.

\begin{definition}[Late and early mixed responses]\label{p03b:b6:d-mixed}
Let $X$ be the late table, $P_U,P_V$ orthogonal projectors with $P_UP_V=0$, $Z_U=XP_U$, $Z_V=XP_V$, and let $g$ be the actual subsequent computation from the late table to the observable result.
\begin{enumerate}
 \item The \emph{late mixed response} is
 \[
  C_l(t,s)=g(X)-g(X-tZ_U)-g(X-sZ_V)
                   +g(X-tZ_U-sZ_V).
 \]
 \item Let $X_a$ be the early table, $F$ the actual suffix (Definition~\ref{p03b:b5:d-transfer-defect}) truncated at the late table, that is, the composition of actual operations from the early table to the late one, and $X=F(X_a)$. Put
 \[
  Y(t)=F(X_a(1-tP_U)),\qquad W=DF(X_a)[X_aP_U].
 \]
 The \emph{early mixed response}, that is, the mixed response under early removal of the first direction and late removal of the second, is
 \[
  C_e(t,s)=g(X)-g(Y(t))-g(X(1-sP_V))
                  +g(Y(t)(1-sP_V)).
 \]
 The difference $E=W-Z_U$ is called the \emph{transfer defect} of the first direction.
 \item Let $G_j$ be a chain of actual operations, $X_{j+1}=G_j(X_j)$. The \emph{transported tangent direction} is given by the rule
 \[
  W_e=X_eP_U,\quad W_{j+1}=DG_j(X_j)[W_j].
 \]
 Its \emph{defect} at step $j$ is $E_j=W_j-X_jP_U$, and the \emph{local tangent defect} of the operation $G_j$ is the difference $DG_j(X_j)[X_jP_U]-X_{j+1}P_U$. It must not be confused with the local transfer defect of Definition~\ref{p03b:b5:d-transfer-defect}.
\end{enumerate}
Here
\begin{itemize}
 \item $Z_U$ and $Z_V$ are the components of the late table that the first and the second removal take away;
 \item $t$ and $s$ are the amplitudes of the first and the second removal;
 \item $Y(t)$ is the late table after the early removal of the first direction with amplitude~$t$;
 \item $W$ is the direction of the early removal transported to the late table by the derivative of the suffix.
\end{itemize}
\end{definition}

\begin{theorem}[Finite and tangent mixed response]\label{p03b:b6-5}
Let the objects of Definition~\ref{p03b:b6:d-mixed} be given, let the subsequent computation $g$ be of class $C^2$ on the admissible domain of small interventions, and let the suffix $F$ be of class $C^1$.
\begin{enumerate}
 \item As $t,s\to0$ the late mixed response satisfies
 \[
  \frac{C_l(t,s)}{ts}\longrightarrow H_l=D^2g(X)[Z_U,Z_V].
 \]
 \item If $Q$ is a fixed linear output projector and $QH_l\ne0$, then $QC_l(t,s)\ne0$ for all sufficiently small positive $t,s$.
 \item As $t,s\to0$ the early mixed response has the limit
 \[
  \frac{C_e(t,s)}{ts}\longrightarrow
  H_e=D^2g(X)[W,Z_V]+Dg(X)[WP_V].
 \]
 \item Let $g$ act columnwise on the complete table, let its derivatives be bounded on the corresponding states of each label, $\|D^2g\|\leq M_2$, $\|Dg\|\leq K_1$, and let $Q$ be contracting. Then
 \[
  \|Q(H_e-H_l)\|_{L^2}
  \leq M_2\sup_\omega\|Z_V(\omega)\|\|E\|_{L^2}
        +K_1\|EP_V\|_{L^2}.
 \]
 \item If the right-hand side of this estimate is strictly less than $\|QH_l\|_{L^2}$, the early mixed response is also nonzero for all sufficiently small positive parameters.
 \item The defect of the transported tangent direction satisfies the recursion
 \[
  E_{j+1}=DG_j(X_j)[E_j]+
          DG_j(X_j)[X_jP_U]-X_{j+1}P_U.
 \]
 \item Consequently, this defect is bounded by the sum of local tangent defects with the products of the subsequent norms of the derivatives.
 \item An affine operation consistent with the supports has zero local tangent defect.
 \item An identity bypass branch does not contribute an additional term to the local tangent defect.
\end{enumerate}
\end{theorem}

The proof and the finite estimate of the remainder are given in Appendix~\ref{p03b:tangent-proofs}.

The second term in $H_e$ is essential: the transported early direction may change the component that is removed at the late boundary. It cannot be excluded from the formula on the basis of $P_UP_V=0$ alone. A zero mixed differential response does not exclude a nonzero response under a finite intervention or of a higher order. The tangent law does not replace the finite estimate of Theorem~\ref{p03b:b5-5}.

Independent variation of an argument is a causal test only when the admissibility of pairs in which the remaining live arguments (Definition~\ref{ltint:p00:boundary}) are fixed has been established. A nonzero contrast on such a pair proves the essentiality of the argument for the given observation; zero contrasts on all such pairs prove independence within this contract. For a group of arguments a joint essentiality is possible that is not detected by separate natural readings. An abstract factor is not by itself a proven independently variable physical argument. The experimental difference between the external accessibility of content and the actual formulation from an internal state is demonstrated, in particular, by the work \cite[Sections~2.5--2.6, 3.2--3.4]{p03b-hatua2026}: under separate variation of the input content and of an edited internal direction, high accuracy on consistent probes does not guarantee reading of the internal direction. The formation of a semantic class and its participation in the next act of computation require independent proof.

\subsection{Recovery of invariants from the output}\label{p03b:b7}

In which cases can the value of a feature at an intermediate boundary be learned from the output of a transformer? The answer depends on which inputs may occur. The subsection considers two cases. In the first, one must find all distinctions that are preserved on the entire given domain of inputs. In the second, the source is allowed to choose the inputs, and one must determine how many messages it can transmit without error.

First, the observation of the output at a given boundary and the recoverable function of a label are introduced (Definitions~\ref{p03b:b7-domain} and~\ref{p03b:b7-recover}). Theorem~\ref{p03b:b7-factor} describes all recoverable functions through the components of the overlap graph of responses, and Corollary~\ref{p03b:b7-rank} counts the independent features. Then an error-free code is defined (Definition~\ref{p03b:b7-source}), and Proposition~\ref{p03b:b7-code} finds the largest number of messages. Proposition~\ref{p03b:b7-precision} relates both quantities to the precision of the observation. In Proposition~\ref{p03b:b7-example} one and the same transformer transmits two messages, although on the entire domain no nonconstant feature of the family under consideration can be recovered.

A feature is computed at an intermediate boundary, while only the output is observed. Between them lies the entire remaining part of the computation. Therefore one must specify which cases are possible, what is transmitted through the boundary, and which responses are considered admissible if the output is known inexactly.

\begin{definition}[Observation of the output at a given boundary]\label{p03b:b7-domain}
We fix the parameters of the instance, the complete live boundary of the computation (Definition~\ref{ltint:p00:boundary}), and a family of text continuations common to all cases. Consider the following objects:
\begin{itemize}
\item $D$~--- a nonempty finite set of admissible \emph{cases};
\item $Z(x)$~--- the state of the complete live boundary in the case $x\in D$, which includes all varying inputs of the subsequent computation, in particular the data of the bypass branches, the contents of memory, positions and masks;
\item $\mathcal C$~--- the family of continuations, and $F_c$~--- the entire remaining part of the computation from the boundary to the observable output for the continuation $c\in\mathcal C$;
\item $R(x)$~--- the \emph{standard observation}, that is, the outputs of the model for all continuations:
\[
 R(x)=\bigl(F_c(Z(x))\bigr)_{c\in\mathcal C};
\]
\item $I(x)$~--- the value of a previously given classifier of invariants of the boundary, and $A=I(D)$~--- the set of its values, which are called \emph{labels};
\item $O(x)\subseteq Y$~--- a nonempty set of \emph{admissible observations} in the case $x$, where $Y$ is the observation space.
\end{itemize}
For an exact observation $O(x)=\{R(x)\}$. For a label $a$ we put
\[
 U(a)=\bigcup_{\substack{x\in D\\ I(x)=a}} O(x).
\]
The set $U(a)$ consists of all responses that the label $a$ can give. For a single run we take one continuation. In all runs with a given $x$ the state of the boundary is the same.
\end{definition}

The completeness of the boundary is needed already to define $F_c$. For a fixed continuation, the arguments of each subsequent node of the computation are either given on the boundary, or obtained in preceding nodes, or fixed. By induction this determines the entire output. When two transformers are connected, the actual transformation of data at their junction is also part of the computation. The domain of naturally attainable states and the domain of permitted interventions are specified separately, as in Subsection~\ref{p03b:b6}.

The tolerance on the observation applies to the entire vector $R(x)$, and not to each of its coordinates separately. The following example shows why this is important.

\begin{example}
Let the observation consist of two binary outputs, let the label $a$ admit the responses $00$ and $11$, and let the label $b$ admit the responses $01$ and $10$. The sets $U(a)=\{00,11\}$ and $U(b)=\{01,10\}$ do not intersect, so the label is recovered from the pair of outputs. At the same time, each coordinate separately takes both values for both labels. If the joint observations are replaced by all combinations of admissible coordinates, this distinction disappears.
\end{example}

A feature of the boundary is a function of the label. It is recovered from the output if one and the same rule gives its value for every admissible response.

\begin{definition}[Recoverable function]\label{p03b:b7-recover}
In the setting of Definition~\ref{p03b:b7-domain}, a function $f$ on the set of labels $A$ is called \emph{recoverable} if there exists a single rule $d$ on the union of all $U(a)$ such that
\[
 d(y)=f(a)\qquad (a\in A,\ y\in U(a)).
\]
\end{definition}

If two labels admit a common response, then they cannot be distinguished by this response, and a recoverable function must take one value on them. It is convenient to represent such pairs of labels by the edges of a graph. For an inexact observation we apply the overlap partition of Nair~\cite[Definitions~3.1 and~3.2, Lemma~3.1, Theorem~3.1]{b7-nair}. The conditional sets of labels in this partition consist of all labels compatible with a single response.

\begin{definition}[Overlap graph of responses]\label{p03b:b7-graph}
The \emph{overlap graph of responses} is the graph $G$ on the set of labels $A$ in which two distinct labels $a,b$ are joined by an edge if and only if
\[
 U(a)\cap U(b)\ne\varnothing.
\]
Denote
\begin{itemize}
\item $K(a)$~--- the connected component of the label $a$ in the graph $G$;
\item $q$~--- the number of connected components;
\item $S(y)$~--- the set of labels compatible with the response $y$:
\[
 S(y)=\{a\in A:y\in U(a)\}.
\]
\end{itemize}
\end{definition}

The connected component is the most detailed information about a label that can be learned from the output on the entire domain.

\begin{theorem}[Extraction on the entire domain]\label{p03b:b7-factor}
\begin{enumerate}
\item A function on $A$ is recoverable if and only if it has the form $g\circ K$. The function $g$ is uniquely determined.
\item To extract $K$ from an admissible response $y$, it suffices to choose any label from the set $S(y)$ and to take its component.
\end{enumerate}
\end{theorem}
\begin{proof}
\textit{Item~1, necessity.} A common response at the endpoints of an edge forces equality of the values of $f$. Along a chain, equality is transferred to the entire component. Every component is represented in $A$, so its value $g$ is unique.

\textit{Item~2 and sufficiency in Item~1.} For any admissible response the set $S(y)$ is nonempty, and all its elements lie in one component, since they share the response $y$. The extraction rule yields this component and thereby the value of $g$ on it.
\end{proof}

For an exact observation this theorem agrees with Theorem~\ref{p03b:b1-1}: the components of the overlap graph are the classes of the maximal common factor of the classifier and the observation. Here $E_f$ is the relation of equality of the values of the observation $f$, and $\vee$ is the closure of the union of relations (Definitions~\ref{p03b:d-observation} and~\ref{p03b:d-lattice}).

\begin{lemma}[Relation to the common factor]\label{p03b:b7-common}
\begin{enumerate}
\item For an exact observation, the relation of equality of the values of $K\circ I$ on $D$ equals
\[
 E_{K\circ I}=E_I\vee E_R.
\]
\item For an arbitrary tolerance, the same equality holds on the set of pairs $(x,y)$ with $y\in O(x)$ for the two maps $(x,y)\mapsto I(x)$ and $(x,y)\mapsto y$.
\end{enumerate}
\end{lemma}
\begin{proof}
\textit{Item~1.} The relation $E_{K\circ I}$ contains $E_I$ and $E_R$. Conversely, each edge of a path in the graph $G$ is represented by two cases with equal $R$, and adjacent pairs are joined by cases with equal $I$. Therefore each pair from $E_{K\circ I}$ is joined by a chain of relations $E_I$ and $E_R$. \textit{Item~2.} The same argument applies to the indicated pairs and maps.
\end{proof}

There may be infinitely many responses, but for extraction it is essential only which labels are compatible with them.

\begin{lemma}[Finite record of responses]\label{p03b:b7-finite}
\begin{enumerate}
\item There exist at most $2^{|A|}-1$ distinct nonempty sets $S(y)$, even if the set $Y$ is infinite.
\item Replacing a response $y$ by the set $S(y)$ preserves the overlap graph.
\end{enumerate}
\end{lemma}
\begin{proof}
\textit{Item~1.} Each $S(y)$ is a nonempty subset of the set $A$. \textit{Item~2.} Two labels have a common response exactly when they belong to one set $S(y)$.
\end{proof}
To compute the components, a table of intersections suffices, and to extract from a given $y$ it suffices to find one compatible label. Whether these checks can be carried out for specific sets $U(a)$ requires justification.

The number of classes and the dimension of the space of recoverable functions are related in the same way as in Theorem~\ref{p03b:b1-2}. Constant functions are always recoverable and say nothing about the label, so the dimension is counted without them.

\begin{corollary}[Number of independent features]\label{p03b:b7-rank}
For a previously chosen subspace $V\subseteq\mathbb R^A$, the dimension of the recoverable part modulo constants equals
\[
 \dim V-\operatorname{rank}(CB)-\dim(V\cap\mathbb R\mathbf 1),
\]
where
\begin{itemize}
\item $B$ sends the coordinates in the chosen basis of $V$ to the values of the function on $A$;
\item $C$ takes the differences of values at the endpoints of the edges of $G$ for any fixed orientation of the edges;
\item $\mathbf 1$~--- the constant function with value one.
\end{itemize}
For $V=\mathbb R^A$ this dimension equals $q-1$.
\end{corollary}
\begin{proof}
By Theorem~\ref{p03b:b7-factor}, the recoverable part equals $B(\ker(CB))$. We apply the rank theorem and take into account the injectivity of $B$. All constant functions in $V$ are recoverable, so the dimension of their subspace is subtracted in full. One may keep only the edges of a spanning forest, since equality of values is transferred along a path. For the full space, the indicators of the components form a basis of the recoverable part before passing to the quotient modulo constants.
\end{proof}

\paragraph*{Checking a given signature.}
Suppose that the task requires recovering a signature $P$ (Definition~\ref{p03b:d-signature}) precisely as a function of the invariants. The check consists of two steps.
\begin{enumerate}
\item We check that $P=p\circ I$, that is, that $P$ is constant for a fixed label.
\item We check the equality of the values of $p$ at the endpoints of each edge of the graph $G$.
\end{enumerate}
If all joint variants of $k$ binary features must be readable and every variant occurs, it is necessary that
\[
 2^k\le q,
\]
since the components are mapped onto all the variants. This inequality alone is not sufficient.

\begin{example}
Let the components of the graph be $\{a,b\}$ and $\{c\}$, so that $q=2$. A binary signature $p$ with $p(a)\ne p(b)$ is not recoverable, although $2^1\le q$: the labels $a$ and $b$ have a common response. A signature with $p(a)=p(b)\ne p(c)$ is recoverable.
\end{example}

\paragraph*{Transmission of chosen messages.}
Until now the recovery rule had to work on all labels of the domain. Now we consider a source that is allowed to choose the messages to be transmitted. It may give up labels that are easy to confuse and transmit only well distinguishable ones.

\begin{definition}[Admissible code]\label{p03b:b7-source}
Let $\mathcal F$ be a family of sets of labels that the source may offer within a single experiment. The empty set is included in $\mathcal F$. For each chosen label $a$, all responses from $U(a)$ are retained. A set $S\in\mathcal F$ forms an \emph{error-free code} if the transmitted label from $S$ can be recovered from any admissible response.
\end{definition}

The criterion for a single use of a channel is due to Shannon~\cite[section \emph{The Zero Error Capacity}]{b7-shannon}. Here one must also establish that the source admits the chosen set. A set of vertices of a graph is called \emph{independent} if no two of its vertices are joined by an edge. The largest cardinality of an independent set of the graph $G$ is called the \emph{independence number} and is denoted $\alpha(G)$.

\begin{proposition}[Maximum number of messages]\label{p03b:b7-code}
\begin{enumerate}
\item The largest number of labels that can be transmitted without error equals
\[
 m=\max\{|S|: S\in\mathcal F,\ S\text{ independent in }G\}.
\]
\item The equality $m=\alpha(G)$ holds exactly when the source admits at least one independent set of largest cardinality.
\end{enumerate}
\end{proposition}
\begin{proof}
Adjacent labels may give the same response, so an error-free code is independent. If, however, $S$ contains no adjacent labels, then for a transmission from $S$ the set $S\cap S(y)$ consists of a single label. This gives the recovery rule and proves Item~1. Item~2 follows from Item~1 and the definition of the independence number.
\end{proof}

Choosing one label from each component, we obtain an independent set. Therefore $q\le\alpha(G)$. A restriction on the source may give $m<q$, for example if only singleton sets and the empty set are allowed and $q>1$.

Several cases may correspond to one label. If the source chooses not only labels but also the cases themselves, it can exclude those realizations of a label that give an ambiguous response. A set of cases that is allowed to be used in a single experiment will be called a \emph{table of cases}.

\begin{corollary}[Choice of realizations of a single label]\label{p03b:b7-table}
Let a nonempty family of admissible tables of cases $T\subseteq D$ be given, including the empty table. Each table contains all the realizations of labels that are mandatory for it. Then the largest number of messages equals the maximum of $|I(T)|$ over the permitted tables satisfying the condition
\[
 x,x'\in T,\quad O(x)\cap O(x')\ne\varnothing
 \quad\Longrightarrow\quad I(x)=I(x').
\]
\end{corollary}
\begin{proof}
For each table we construct the unions $U(a)$ only over the cases in $T$. An intersection of two such unions for distinct labels is equivalent to a violation of the stated condition. It remains to apply Proposition~\ref{p03b:b7-code} to the full set of active labels of the table.
\end{proof}

\begin{example}
Consider the three cases $(a,0),(a,1),(b,1)$, in which the first coordinate gives the label and the second the exact response. The labels $a$ and $b$ have the common response $1$, so $\alpha(G)=1$. If it is permitted to keep the first and the last cases, then two labels can be transmitted. If, however, the whole set $U(a)$ is preserved for each remaining label, it suffices to restrict the original graph to these labels.
\end{example}

\paragraph*{Precision of the observation.}
The edges of the graph depend on how precisely the output is known. A more precise observation removes edges and cannot decrease either $q$ or $m$. If the admissible responses form a ball around the exact output, then an edge is determined by the distance between the outputs.

\begin{proposition}[Refinement of the observation and the error threshold]\label{p03b:b7-precision}
\begin{enumerate}
\item Let $A$ and $\mathcal F$ be fixed, and let an admissible former observation for the same label be obtained from the new observation by a single rule. Then $q$ and $m$ do not decrease, and all recoverable functions are preserved.
\item Let $O(x)$ be the closed ball of radius $\eta\ge0$ centered at $R(x)$ in a common convex subset of a normed space. For distinct labels $a,b$ denote by $\delta(a,b)$ the smallest distance between their exact outputs:
\[
 \delta(a,b)=\min_{\substack{I(x)=a\\ I(x')=b}}\|R(x)-R(x')\|.
\]
The labels are adjacent precisely when $\delta(a,b)\le 2\eta$.
\item Under the conditions of Item~2, for $p$ to be recoverable it is necessary and sufficient that
\[
 \delta(a,b)>2\eta\qquad\text{for }p(a)\ne p(b).
\]
\end{enumerate}
\end{proposition}
\begin{proof}
\textit{Item~1.} A common new response gives a common former response. Hence every edge of the new graph was also an edge of the former one. It follows that every new component lies in one of the former ones, and the former independent sets remain independent. The statement about functions follows from Theorem~\ref{p03b:b7-factor}.

\textit{Item~2.} If two balls intersect, the distance between the centers does not exceed $2\eta$ by the triangle inequality. Conversely, the minimum is attained on a finite domain. The midpoint of the segment between the chosen centers lies in the admissible domain and, for $\delta(a,b)\le 2\eta$, belongs to both balls.

\textit{Item~3} is the criterion of equality of $p$ on the edges of the graph.
\end{proof}

If the sets $U(a)$ are known only approximately, their outer estimates add possible edges and give lower bounds on $q$ and $m$. Inner estimates give upper bounds while keeping the same set of labels.

In Theorem~\ref{p03b:b5-1} the gap gives a sufficient guarantee. Here all points of the ball are admissible, so tangency already rules out distinguishability. For binary systematic codes, a similar restriction on pairs with different values of the function is introduced by Lenz et al.~\cite[Definition~1]{b7-lenz}. For a linear target function in a network code, Wei et al.~\cite[Theorem~III.1]{b7-wei} recover the value from the unique compatible class. For an arbitrary target function in a linear network code, Zhou and Fu~\cite[Definition~3, Theorem~IV.1]{b7-zhou} measure the distance by the minimal number of link errors. In our case the distance is measured directly at the output.

\begin{remark}[Comparison of complete live boundaries]\label{p03b:b7-cuts}
Boundaries can be compared on the same cases under consistent observations. If labels, responses and permitted sets correspond to each other bijectively, preserving the membership $y\in U(a)$, then the graphs are isomorphic and both numbers coincide.

In particular, let each time the entire state $Z$ be taken for $I$ and the same exact output $R$ be observed. Then $E_Z\subseteq E_R$, and by Theorem~\ref{p03b:b7-factor}, on every such boundary $q=|R(D)|$. To trace the fate of a particular family of invariants, its classifier must be specified separately.
\end{remark}

\paragraph*{Example of a transformer.}
The difference between $q$ and $m$ arises already for a transformer with a single attention head. The following example uses causal attention~\cite[sections~3.2.1 and~3.2.3]{b7-attention} and root-mean-square normalization~\cite[formula~(4)]{b7-rms} with a positive additive constant under the root. Uniform reading under equal scores is a special case of Definition~\ref{ltint:p00:f04}, and the normalization is taken from the profile described in Proposition~\ref{ltint:p00:src:a08:prop:rms}.

\begin{proposition}[Two messages with one component]\label{p03b:b7-example}
There exists a two-block causal transformer of width two with the following property. On the four prefixes $00,01,10,11$, the label at the boundary between the blocks distinguishes the number of ones. The source admits all sets of labels with all their realizations preserved. We observe the distribution of the next token in the binary simplex with closed tolerance $\eta$ in the maximum norm. Then
\[
 (q,m)=
 \begin{cases}
 (3,3),&0\le\eta<1/8,\\
 (1,2),&1/8\le\eta<1/4,\\
 (1,1),&1/4\le\eta.
 \end{cases}
\]
\end{proposition}
In the construction of Appendix~\ref{p03b:b7-example-proof} the three values of the label give token-1 probabilities equal to $1/4$, $1/2$ and $3/4$. At tolerance $\eta=1/8$ the sets of observations for adjacent labels touch, and the graph becomes connected. The extreme labels remain distinguishable for $\eta<1/4$. Therefore for $1/8\le\eta<1/4$ no nonconstant feature of the number of ones is recoverable on the entire domain, but the source can transmit two messages by choosing the extreme labels.

The extraction rule acts on the standard responses of the scheme. The possibility of realizing it by a given class of readers and the causal role of a particular carrier require separate checks.

\subsection{Completeness of the Operational System of Invariant Structures}\label{p03b:conclusion}

In this subsection the local selection of subsection~\ref{p03b:b1}, the joint observations of subsection~\ref{p03b:b2}, the laws of transformation of subsection~\ref{p03b:b3}, the formation of relative classes of subsection~\ref{p03b:b4}, the quantitative estimates of subsection~\ref{p03b:b5}, and the extension of the domain of probes of subsection~\ref{p03b:b6} are united into a single system. First the initial data are listed and the system of objects built from them is named (Definition~\ref{p03b:b8:d-system}). Then Theorem~\ref{p03b:b-full} establishes the completeness of this system.

Completeness of the system means an exhaustive classification within the framework of the given independent invariants and actual operators. It does not assert the presence of all special symmetries. Nor does it assert the physical realizability of any abstract factor.

The completeness theorem collects the objects of all previous subsections. To state it, one needs to list the data that are fixed in advance and independently of the readers being verified, and to name the collection of objects built from these data.

\begin{definition}[Operational data and operational system]\label{p03b:b8:d-system}
\emph{Operational data} is the following set of objects.
\begin{enumerate}
 \item One instance of a typed causal computation graph (Definition~\ref{p03b:d-probes}) with common parameters $\theta$, actual partial operations (Definition~\ref{p03b:d-action}), complete live boundaries (Definition~\ref{ltint:p00:boundary}), marked arguments, and tied parameters.
 \item A compatible domain $D$ of admissible labeled objects on each compared type, natural or explicitly extended.
 \item For each invariant family of Chapter~\ref{p03a:chapter} (Section~\ref{p03a:catalog}, Table~\ref{pci:tab:invariant-families}), an independent complete classifier $I_i$ on the proved domain of its completeness (Definition~\ref{p03b:d-classifier}) or an independently given class of candidate functions $V_i$ (Definition~\ref{p03b:d-selection}).
 \item For each actual observation $R_j$, its actual value on the common domain.
 \item Independently given target signatures $P$ (Definition~\ref{p03b:d-carrier}) and denominators of relative classes (Definition~\ref{p03b:d-relative}).
\end{enumerate}
Additional algebraic, metric, topological, equivariant, and differential conditions are assumed only in the corresponding contracts (Definition~\ref{p03b:d-contract}).

The \emph{operational system of invariant structures} is the collection of all accessible invariant factors built from the operational data, their joint combinations, induced partial operations, relative functional classes, and admissible extensions. A \emph{joint typed isomorphism} of two such systems is a set of bijections of the factors of all types that are consistent with all canonical surjections and induced operations of the systems.
\end{definition}

\begin{theorem}[Completeness of the operational system of invariant structures of an abstract causal transformer]\label{p03b:b-full}
Let operational data be given (Definition~\ref{p03b:b8:d-system}). There exists an operational system of invariant structures that is canonical up to joint typed isomorphism. Its completeness consists in the following.

\begin{enumerate}
\item \textbf{Local selection.}
For joint classifiers $I=(I_i)_{i\in S}$ and a joint observation $R_J=(R_j)_{j\in J}$ (Theorem~\ref{p03b:b2-1}) the maximal common factor (Definition~\ref{p03b:d-common}) is unique:
\[
 K_{S,J}=D\Big/\left(
 \bigcap_{i\in S}E_{I_i}\ \vee\
 \bigcap_{j\in J}E_{R_j}\right),\qquad
 \mathcal A(K_{S,J})=\mathcal A(I)\cap\mathcal A(R_J).
\]
On a finite domain its classes are the components of a bipartite graph of probes. For the basis matrix $B_i$ of the class $V_i$ and the contrast matrix $C_R$ (Definition~\ref{p03b:d-selection}) the exact selection equals
\[
 V_i^R=B_i\ker(C_RB_i),\qquad
 \dim V_i^R=\dim V_i-\operatorname{rank}(C_RB_i).
\]
For a bounded reading class $W$ the selection equals $V_i\cap R^*W$. Theorems~\ref{p03b:b2-3}--\ref{p03b:b2-5} and Appendix~\ref{p03b:operator-matrix} give a substantive classification for the twelve invariant families and the eight actual operator contracts (Definition~\ref{p03b:d-operator-contracts}), including the exact specialization for attention. No conditional classifier is applied outside its domain of completeness.

\item \textbf{Jointness and transformations.}
The inclusions $S\subseteq S'$ and $J\subseteq J'$ define canonical consistent surjections $K_{S',J'}\to K_{S,J}$. The joint factor is in general strictly stronger than the collection of separately selected factors. A partial operation descends to the declared compatible tuples (Definition~\ref{p03b:d-descent}) if and only if its definedness is saturated with respect to the input factor and the output factor is constant on its defined fibers. For weak descent only the second condition is required. The induced arrows are unique and consistent under composition. A sequence of complete live boundaries, each of which is determined by the previous one, gives a monotone loss of the original distinctions (Theorem~\ref{p03b:b3-2}). Under the corresponding conditions the contextual, orbital, and relative laws and the character laws of Theorems~\ref{p03b:b3-1}--\ref{p03b:b3-6} hold. The existence of all local maximal factors does not guarantee the descent of all operations.

\item \textbf{Formation.}
For an actual node $v$ with an accessible hull $V_v$ and a given previous or ancestral hull $U_v$, the exact formation module in this class (Definition~\ref{p03b:d-birth}) equals
\[
 B_v=(U_v+V_v)/U_v.
\]
It is nonzero if and only if $V_v\not\subseteq U_v$. Its order and pure or mixed coordinate supports (Definitions~\ref{p03b:d-order} and~\ref{p03b:d-pure}) are determined by the filtration $(W\cap(U+F_{\leq k}))/U$ and the intersections with $q(\mathcal H_S)$ in the sense of Theorems~\ref{p03b:b4-2} and \ref{p03b:b4-3}. Under alignment of classes, denominators, and transitions these modules are invariant. Proposition~\ref{p03b:b3-5} gives an exact criterion of sufficiency of probes. Theorems~\ref{p03b:b3-6}, \ref{p03b:b4-4}, \ref{p03b:b4-5} and Proposition~\ref{p03b:b4-6} establish conditional restrictions on degree, localization, and identifiability. A new representable function on a complete live boundary does not increase the complete information algebra. Unconditional formation or causal use for arbitrary $\theta$ is not asserted.

\item \textbf{Sufficient carriers.}
For given $P,R$ all informationally sufficient accessible carriers $J$ (Definition~\ref{p03b:d-carrier}) are exhausted by the interval
\[
 E_R\subseteq E_J\subseteq E_P,
 \qquad
 \mathcal A(P)\subseteq\mathcal A(J)\subseteq\mathcal A(R).
\]
For carriers invariant with respect to $I$ the lower bound of the relations is replaced by $E_R\vee E_I$. The interval is nonempty if and only if its bounds are comparable in the stated order. On a finite domain the number of abstract carriers equals the product $\prod_{p\in P(D)}\operatorname{Bell}(n_p)$, where $n_p$ is the number of distinct values of $R$ within the class $P=p$; for invariant carriers the maximal common factor is taken in place of $R$. For a catalog of actual ports, sufficient and minimal coalitions (Definition~\ref{p03b:d-coalition}) are exactly characterized by the covering of pairs distinguished by $P$, according to Theorem~\ref{p03b:b2-2} and Lemma~\ref{p03b:l-coalition}. This is not a statement about the physical realization of all intermediate factors.

\item \textbf{Extension and interventions.}
Under an extension $D\subseteq D^*$ and given $R^*,P^*$ the old factor $J$ has a consistent extension (Definition~\ref{p03b:d-extension}) if and only if
\[
 E_{R^*}\subseteq E_{P^*},\qquad
 E_{R^*}|_{D\times D}\subseteq E_J\subseteq E_{P^*}|_{D\times D}.
\]
Without the requirement on $P^*$, the first inclusion on the old domain suffices. For an invariant extension $E_{R^*}\vee E_{I^*}$ is used in place of $E_{R^*}$. The most distinguishing extension is obtained by adjoining the lifted old relation, and the remaining extensions are its admissible coarsenings. For a finite many-sorted diagram of given actual partial operations, including admissible interventions, the closure of Theorem~\ref{p03b:b6-1} gives the most distinguishing consistent system or proves the impossibility of preserving the required distinctions. The natural remainder (Definition~\ref{p03b:d-residual}) and the criteria of independence of the response from the representative are given by Theorem~\ref{p03b:b6-2}. The exact class of alignments of projective removal and the mixed contrasts (Definition~\ref{p03b:d-ablation}) are given by Theorem~\ref{p03b:b6-3}. Observability is not identified with an operational action.

\item \textbf{Quantitative consequences.}
Under the corresponding declared contracts, the laws of preservation of separability with a gap, of stability of relative projectors, of differential transport, of direct and inverse metric control, and of observational and physical defects of Theorems~\ref{p03b:b5-1}--\ref{p03b:b5-5} hold. The relative transport norm (Definition~\ref{p03b:d-transport}) and the finite or tangent mixed response of Theorems~\ref{p03b:b6-4} and \ref{p03b:b6-5} establish exact conditional bounds of interventional definability and transport. A positive gap, a small defect, and smoothness are not unconditional properties of the system.
\end{enumerate}
\end{theorem}

The observation factors and the conditions of descent of partial operations determine the qualitative part of the classification (items~1, 2, and~4). The laws of formation and extension (items~3 and~5) refine it under passage between boundaries of the computation. The quantitative conclusions of item~6 are obtained on these same factors under the corresponding operator conditions. The proof is given in Appendix~\ref{p03b:b-full-proof}.

Uniqueness is understood here up to a consistent isomorphism of typed factors on the declared domain of probes and for the given readers. The universal property of a factor ensures uniqueness for fixed relations. The conditions of descent, extension, and alignment of interventions establish when actual operations connect these factors.

Under an extension of the domain of probes it is useful to know how the algebra of a factor on the extended domain is related to the algebra of the factor on the original domain. For the complete class of functions, restriction to the original domain loses nothing.

\begin{lemma}[Restriction of the algebra of a factor]\label{p03b:b8:l-restriction}
Let $D\subseteq D^*$, $Y$ an observation on $D^*$, $Y|_D$ its restriction to~$D$, and $P$ a signature on~$D$. Denote by $\operatorname{res}_D$ the restriction of functions from $D^*$ to~$D$.
\begin{enumerate}
 \item For the complete class of functions on the extended domain
 \[
  \operatorname{res}_D\mathcal A(Y)=\mathcal A(Y|_D).
 \]
 \item The equality of $\operatorname{res}_D\mathcal A(Y)$ with $\mathcal A(P)$ is equivalent to the equality of the relations $E_{Y|_D}$ and~$E_P$ on~$D$.
 \item The inclusion $\mathcal A(P)\subseteq\operatorname{res}_D\mathcal A(Y)$ is equivalent to the inclusion $E_{Y|_D}\subseteq E_P$.
\end{enumerate}
\end{lemma}
\begin{proof}
\textit{Item~1.} The restriction of a function constant on the fibers of~$Y$ is constant on the fibers of~$Y|_D$. Conversely, a function from $\mathcal A(Y|_D)$ has the form $j\circ Y|_D$ with a function~$j$ on the attained image $Y(D)$. Any function on $Y(D)$ can be arbitrarily extended to $Y(D^*)$, and the composition of the extension with~$Y$ lies in $\mathcal A(Y)$ and restricts to $j\circ Y|_D$.

\textit{Items~2 and~3.} By item~1 both statements refer to the algebras $\mathcal A(Y|_D)$ and $\mathcal A(P)$ on~$D$. Inclusion of the algebras of factors is equivalent to the reverse inclusion of the equality relations (Theorem~\ref{p03b:b2-2}).
\end{proof}

For a bounded linear observation catalog such an extension does not follow automatically.

For a family of actions with alternative executions, the following are added to this system: the relation of actual executions~\eqref{p03b:alg-relation-def} (Definition~\ref{p03b:alg-relation}), the lifting condition~\eqref{p03b:alg-B2} (Theorem~\ref{p03b:alg-rel-desc}), and the stable refinement~\eqref{p03b:alg-B3} (Proposition~\ref{p03b:alg-refinement}). In contrast to the algebra of real functions on fibers, this is a typed algebra of actual actions and their compositions. The measures of joint participation and of the complete response are applied to it (Definitions~\ref{p03b:alg-participation} and~\ref{p03b:alg-D4}). For a random action, condition~\eqref{p03b:alg-C1} (Theorem~\ref{p03b:alg-kernel}) is additionally applied. These constructions preserve the domain of Theorem~\ref{p03b:b-full} and do not require a new symmetry of the graph.

Let us compare Theorem~\ref{p03b:b-full} with related settings.

A close but different question is posed in the work of Sun and Toneva \cite[Definitions~4.2--4.4, 5.1--5.3, Section~6]{p03b-sun2026}: there the interpretations of different models are compared through sets of admissible realizations and the Hausdorff distance between them. Their conditions on alignments, representations, and metrics give estimates of the equivalence of interpretations. In Theorem~\ref{p03b:b-full}, on the contrary, one computation graph is fixed, and completeness refers to the accessible factors of declared observations and their operational laws, without requiring the identification of a unique interpretation or of the parameters of the network.

Spectral identifiability is also considered by Dhor and Chen \cite[Theorems~5.1, 9.2, Corollary~5.5]{p03b-dhor2026}: for a fixed finite-dimensional invariant space of observables, they study the similarity of the Koopman realization and the algebra of spectral projectors of a diagonalizable operator. This is a special object, different from the general system of factors of actual ports. Spectral identifiability is not a condition of Theorem~\ref{p03b:b-full} and does not follow from it.

The distinction between decodability, invariance, and causal use of representations is systematized by Heinzerling and Inui \cite[Section~2, Appendix~B]{p03b-heinzerling2026}. Their criteria refer to the empirical testing of different hypotheses about linear representations; they do not give a complete list of the factors of the actual operations of an arbitrary fixed graph. In addition, Sutter et al. \cite[Definitions~1--3, Theorem~1, Appendix~B]{p03b-sutter2026}, under conditions of separability and controllability, construct an invertible linear alignment that makes it possible to reproduce the expected results of interventions through a combination of different directions. This shows why agreement under a fitted intervention does not by itself establish the natural use of the declared carrier. In Theorem~\ref{p03b:b-full} the object of classification is the previously declared actual observations and operations, and not a fitted causal interpretation.

In the problem of constructing a causal abstraction, Saulus et al.~\cite[Theorems~1--2, Conditions~2--4, Lemma~4]{p03b-saulus2026} consider a factored structural causal graph in which a uniform alignment of interventions is induced. Under additional anchor conditions they establish the identifiability of a Boolean factorization of adjacency up to permutation of factors. This is an identification of the structure of a hidden graph in a given class of models. In Theorem~\ref{p03b:b-full}, on the contrary, the graph and its operations are fixed, and what is to be enumerated is their operational factors, without a statement about the identification of an unknown graph.

Li et al.~\cite[Theorem~3.1, Appendix~C]{p03b-likaba2025}, under conditions of faithfulness of the causal graph, absolute continuity, and smoothness, consider the recovery of a hidden causal model from the joint law of pairs of observations before and after an intervention. Their graph factor is determined by a partition of the set of vertices according to the family of sets of non-descendants of the targets of the intervention. In the present construction, what is factored is not an unknown graph but the set of admissible labeled objects of fixed actual readings. These two kinds of factors are not identified.

M\'eloux et al.~\cite[Sections~2.2--2.4, 3, Figure~2]{p03b-meloux2025} demonstrate, on trained small multilayer perceptrons, the multiplicity of circuits and of their interpretations that satisfy fixed criteria of behavioral and causal alignment. This does not contradict the conditional completeness of Theorem~\ref{p03b:b-full}: canonicity of the system of factors for fixed data does not mean uniqueness of the explanation chosen from this system.

\paragraph{Boundary of the result.}
A complete conditional operational classification has been established: independent structural invariants are matched to all accessible factors of a specific graph and to the exact laws of their transformation. This is not a theorem on the existence of physically realized representatives of each abstract factor. It is also not a classification of all trained parameters and not a proof of the presence of semantic units. In subsequent chapters, the operational laws will be applied to separately defined semantic objects and their causal use. None of these future statements serves as a premise of the present chapter.

\section{The trained transformer}\label{c4:chapter}

Until now we have studied the transformer while leaving aside the question
of the origin of its parameters. The subject of our investigation now
becomes the \emph{accommodation} of the transformer~--- the restructuring of its internal
organization in the course of training on a given language.

Learning the many regularities of a language involves competition
for the limited resources of the transformer. The same elements of the network
take part in the work of different functional ensembles. A change of the
weights needed to learn one regularity can facilitate
or hinder the learning of another.

The hierarchical structure of language opens the possibility of saving these
resources. One and the same semantic pattern enters into many
patterns of higher order. If the transformer has already learned to
recognize it, then to solve a new task it sometimes suffices
to learn to pass the ready result to the next operation. This
may require a considerably smaller change of the weights than
learning the entire computation anew. In turn, by improving the common
way of recognition, the transformer can improve the prediction in
many contexts at once.

The costs of learning and of performing computations are not explicitly included in the
training objective. If two ways of computing give one
and the same prediction, then the values of the loss function coincide as well. Why, then,
in the course of gradient training can the more economical way acquire
an advantage?

We begin with the fact that the law of the language itself determines the price of losing the differences
that are essential for the prediction. It depends on how often
the compared prefixes of the text occur and how different their continuation distributions are.
Comparing this price with the achieved accuracy of the prediction, we establish
which differences the transformer is forced to preserve at each step
of the computation.

We investigate how, in the course of accommodation, the geometry of the internal
representations changes and how it agrees with the ways of their reading.
Special attention is paid to the conditions under which, to achieve a given
accuracy, the transformer is forced to use the result of the previous
operation. Using the example of a finite language we show how, in the course of training,
such a link between operations arises even when the network can
compute this result anew.

Finally, we establish the limits of the conclusions that can be drawn from the very
fact of having been trained. Even on one and the same language, gradient descent,
depending on the initial conditions, can lead to different
local minima. We show that in these minima, with complete
agreement of the predictions, the role of an intermediate result in the subsequent
computation can be different.

In this chapter the parameters of the transformer are obtained by training on a given language, and we determine what trainedness and a small excess risk say about the internal computation. Subsection~\ref{p04:training} defines the expected risk, training, and the trained transformer, and Subsection~\ref{p04:ladder} connects a small risk with the recognition of a hierarchy of semantic patterns. Subsection~\ref{c4:loss} divides the excess loss at an intermediate complete live boundary (Definition~\ref{ltint:p00:boundary}) into the loss of information and the reading error (Definition~\ref{c4:r-excess}) and describes the sensitivity of the prediction to a small change of the argument. Subsection~\ref{c4:ports} finds the differences that the boundary must transmit and the sets of ports that carry them; a port is defined in Definition~\ref{p03b:d-probes}. Subsection~\ref{c4:use} gives sufficient conditions under which a preserved difference is actually used by the subsequent computation. Subsection~\ref{c4:spectral} estimates which directions of differences are transmitted through the linear and the nonlinear parts of the reading and connects them with the curvature of the risk. Subsection~\ref{c4:geometry} compares the geometry of the representation with the geometry of the reading and transfers the natural estimates to mixed inputs (Definitions~\ref{c4:r-realizations} and~\ref{c4:r-substitution}). Subsection~\ref{c4:limits} shows what cannot be inferred from trainedness alone: two computations with identical predictions can use an intermediate result differently. Subsection~\ref{c4:resource} analyzes this on a finite language of two steps: it states the conditions under which accuracy and bounded sensitivity force the second step to use the result of the first, and it compares such use with direct reading along the bypass branch.

\subsection{Training and the trained transformer}
\label{p04:training}

In the preceding chapters the structure of the language and the actual computational operations of the causal transformer were specified. This subsection connects them: it defines how the accuracy of the prediction of the next symbol is measured on the given language and how it changes the parameters of the model. First the language and the predicting model are fixed (Definition~\ref{ltint:p04:setting}). Then the expected risk and the excess risk are introduced (Definition~\ref{p04:o1}), and it is proved that the risk is the sum of the contributions of individual prefixes (Lemma~\ref{p04:risk-prefix}). Next, training is defined (Definition~\ref{p04:o2}), and for it the form of the training signal and the decrease of the risk are proved (Lemmas~\ref{p04:o3} and~\ref{p04:o4}). At the end, the trained transformer is defined (Definition~\ref{p04:o5}).

Causality and prefix consistency are given by Definitions~\ref{ltint:p00:causality} and~\ref{ltint:p00:prefix}, and the output interface and the finite generation law by Definition~\ref{ltint:p00:f13} and Theorem~\ref{ltint:p00:f14}. Trainedness of the model is not assumed in the definition of the risk.

The model receives a prefix of a text and outputs a distribution of the next symbol. Only this distribution depends on the parameters, so it suffices to define the risk through it.

\begin{definition}[Prediction of the next symbol]\label{ltint:p04:setting}
We fix a finite language with law $P$ (Definitions~\ref{p01:d17} and~\ref{p01:d18}) and one finite causal profile (Definition~\ref{ltint:p00:f01}). Consider the following objects:
\begin{itemize}
\item $\Sigma$~--- the alphabet of the language with the end symbol $\mathrm{EOS}$, and $N$~--- the maximal length of a text;
\item $\Theta\subseteq\mathbb R^P$~--- an open domain of independent parameters of the profile, where the exponent $P$ denotes the number of parameters and not the law of the language;
\item $\Xi$~--- the set of prefixes of positive probability without the symbol $\mathrm{EOS}$, including the empty prefix;
\item $q_\theta(x)$~--- the actual \emph{prediction} of the model with parameters $\theta\in\Theta$ after an unfinished prefix $x$ of length less than $N$, that is, a positive distribution on $\Sigma$, continuously differentiable in $\theta$.
\end{itemize}
Causality and prefix consistency mean that the prediction after $x$ does not depend on the still unknown continuation.
\end{definition}

The loss on one text is the sum of the logarithmic losses of the prediction at each of its symbols. The mean loss over the language is called the expected risk. Even the best prediction does not make it zero if the language itself admits several continuations after a prefix. Therefore a lower bound of the risk, determined by the language, is introduced, and the excess over it is measured separately.

\begin{definition}[Expected risk and excess risk]\label{p04:o1}
For a natural text $y=y_1\ldots y_n$, that is, a text of positive probability $P(y)$, we define
\begin{align*}
 \ell(\theta;y)&=\sum_{t=1}^{n}-\ln q_\theta(y_1\ldots y_{t-1})(y_t),\\
 R(\theta)&=\sum_y P(y)\ell(\theta;y),\\
 p_x(a)&=\frac{P(xa)}{P(x)},\\
 R_B&=\sum_{x\in\Xi}P(x)H(p_x),\\
 \Delta_{\mathrm{lang}}(\theta)&=R(\theta)-R_B,\\
 \Delta_x(\theta)&=\sum_{\substack{x'\in\Xi\\x\preceq x'}}
 P(x')\operatorname{KL}(p_{x'}\Vert q_\theta(x')).
\end{align*}
Here
\begin{itemize}
\item $\ell$~--- the total logarithmic loss on the text;
\item $R$~--- the \emph{expected risk} per text;
\item $p_x$~--- the law of the language for the next symbol after the prefix $x$ (Lemma~\ref{p01:ya6});
\item $H$~--- the entropy, and $R_B$~--- the \emph{Bayes lower bound} of the risk;
\item $\Delta_{\mathrm{lang}}$~--- the \emph{excess risk}, that is, the excess of the risk over the Bayes bound;
\item $\operatorname{KL}$~--- the relative entropy, and $x\preceq x'$ means that $x$ is a prefix of the string $x'$;
\item $\Delta_x$~--- the \emph{excess risk over the prefix} $x$, which takes into account this prefix and all its continuations from $\Xi$.
\end{itemize}
\end{definition}
The logarithmic loss function, the entropy, and the relative entropy are related by a standard identity \cite[Example~3]{ltint-training-gneiting2007}.

\begin{example}
Let $\Sigma=\{a,\mathrm{EOS}\}$ and let the language consist of the single text $a\,\mathrm{EOS}$. Then $\Xi$ consists of the empty prefix and the prefix $a$, both laws of the next symbol are concentrated on one symbol, and $R_B=0$. If after each of the two prefixes the model gives the correct symbol probability $1-\varepsilon$, then $R(\theta)=\Delta_{\mathrm{lang}}(\theta)=-2\ln(1-\varepsilon)$, and $\Delta_a(\theta)=-\ln(1-\varepsilon)$. Since the prediction is positive on both symbols, $\varepsilon>0$, and the bound $R_B$ is not attained in this language.
\end{example}

The same prefix enters many texts. Therefore it is convenient to regroup the risk: instead of a sum over texts, take a sum over prefixes, where each prefix enters with a weight equal to its probability.

\begin{lemma}[Decomposition of the risk over prefixes]\label{p04:risk-prefix}
For each configuration $\theta\in\Theta$ the following equalities hold.
\begin{enumerate}
\item The risk is the sum of the contributions of prefixes:
\[
 R(\theta)=\sum_{x\in\Xi}P(x)\sum_{a\in\Sigma}
 p_x(a)(-\ln q_\theta(x)(a)).
\]
\item The excess risk is a weighted sum of relative entropies:
\[
 \Delta_{\mathrm{lang}}(\theta)=\sum_{x\in\Xi}P(x)
 \operatorname{KL}(p_x\Vert q_\theta(x)).
\]
\item The sum of the weights equals the mean length of a text:
\[
 \sum_{x\in\Xi}P(x)=\mathbb E_P|y|.
\]
\end{enumerate}
\end{lemma}
\begin{proof}
\textit{Item~1.} Upon regrouping the sum over texts and positions, the coefficient of the loss on the pair $(x,a)$ equals $P(xa)$. The equality follows from Lemma~\ref{p01:ya2}.

\textit{Item~2} follows from Item~1 and the identity between cross-entropy, entropy, and relative entropy.

\textit{Item~3.} Each text of length $n$ contains exactly $n$ prefixes after which a prediction is made, including the prefix before $\mathrm{EOS}$. Summing their masses gives the equality.
\end{proof}
The weights $P(x)$ do not form a normalized distribution over all prefixes. For the risk per symbol both quantities $R$ and $\Delta_{\mathrm{lang}}$ are divided by $\mathbb E_P|y|$. The lower bound $R_B$ need not be attainable by the given profile. The risk on the natural language differs from the normalized diagnostic risks in the coverage measure.

Now we define how the risk changes the parameters. To separate the properties of the training objective from the randomness of the sample, we consider descent along the exact gradient of the expected risk.

\begin{definition}[Training]\label{p04:o2}
In the mathematical model under consideration, \emph{training} means full gradient descent on the expected risk:
\[
 \theta_{t+1}=\theta_t-\eta\nabla R(\theta_t),\qquad \eta>0.
\]
Here
\begin{itemize}
\item $\theta_t$~--- the parameters after $t$ training steps;
\item $\eta$~--- the step size.
\end{itemize}
The iterates remain in the admissible domain $\Theta$.
\end{definition}

The gradient of the risk inherits its decomposition. Each occurrence of a prefix in the language adds its own summand to the gradient, so frequent prefixes influence the parameters more strongly.

\begin{lemma}[Gradient as a sum over repetitions]\label{p04:o3}
Let $\theta\in\Theta$ be a fixed configuration.
\begin{enumerate}
\item The gradient of the risk decomposes over texts and over prefixes:
\begin{align*}
 \nabla R(\theta)&=\sum_y P(y)\nabla_\theta\ell(\theta;y)\\
 &=\sum_{x\in\Xi}P(x)\sum_{a\in\Sigma}p_x(a)
 \nabla_\theta[-\ln q_\theta(x)(a)].
\end{align*}
\item For a corpus of $M$ independent texts with law $P$, the gradient averaged over texts has expectation $\nabla R(\theta)$.
\item In such a corpus the prefix $x$ occurs on average $MP(x)$ times.
\end{enumerate}
\end{lemma}
\begin{proof}
\textit{Item~1.} We differentiate the finite sum in the definition of the risk and in Lemma~\ref{p04:risk-prefix}. \textit{Items~2 and~3} follow from the linearity of expectation and Definition~\ref{p01:ya1}.
\end{proof}
Each repetition of a prefix contributes a summand of the training signal. Unbiasedness in Item~2 refers to a fixed parameter, and not to a parameter that already depends on the given corpus.

For a sufficiently small step the risk decreases at every training step. The sum of the squared gradients is then finite; Chapter~\ref{sec:ltint-homomorphism} uses this property.

\begin{lemma}[Decrease of the risk under gradient descent]\label{p04:o4}
Let $\nabla R$ be Lipschitz with constant $\Lambda>0$ on a convex set containing the segments of the steps, and let the step be constant with $0<\eta\le1/\Lambda$. Then the following statements hold.
\begin{enumerate}
\item At each step
\[
 R(\theta_{t+1})\le R(\theta_t)-\frac{\eta}{2}
 \|\nabla R(\theta_t)\|^2.
\]
\item The sum of the squared gradients is bounded:
\[
 \sum_{t\ge0}\|\nabla R(\theta_t)\|^2
 \le\frac{2(R(\theta_0)-R_B)}{\eta}.
\]
\item The gradient tends to zero, and every limit point inside $\Theta$ is stationary.
\end{enumerate}
\end{lemma}
\begin{proof}
\textit{Item~1.} The standard descent lemma \cite[Sec.~2, Eq.~(4)]{ltint-training-karimi2016} gives, for $g=\nabla R(\theta)$,
\[
 R(\theta-\eta g)\le R(\theta)-\eta\|g\|^2+
 \frac{\Lambda\eta^2}{2}\|g\|^2.
\]
It remains to substitute the constraint on the step.

\textit{Item~2} is obtained by summing Item~1 and using $R\ge R_B$.

\textit{Item~3.} From the convergence of the series it follows that its nonnegative summands tend to zero. The continuity of the gradient gives the stationarity of the limit point.
\end{proof}
The existence of a limit, the local minimality of a limit point, and the monotonicity of each separate error do not follow from this lemma. The Polyak--\L{}ojasiewicz condition is not required for the stated estimate.

A trained transformer is a model that further training no longer changes and that a small change of the parameters does not improve. The definition does not require its error to be small.

\begin{definition}[Trained transformer]\label{p04:o5}
A \emph{trained transformer} is a configuration $\theta_*$ of a fixed profile on the given language that satisfies two conditions.
\begin{enumerate}
\item Gradient descent has stopped at it, including in the limit.
\item It is a local minimum of the expected risk:
\[
 R(\theta)\ge R(\theta_*)\qquad
 \text{in some neighborhood of $\theta_*$ in $\Theta$.}
\]
\end{enumerate}
\end{definition}
Since the domain $\Theta$ is open, $\nabla R(\theta_*)=0$. Local minimality is part of the definition: the stopping of the descent by itself does not prove it. Small error and global optimality are not assumed.

Results are known on the avoidance of strict saddle points under additional conditions \cite{ltint-training-lee2016} and on local minima and plateaus of multilayer perceptrons \cite{ltint-training-fukumizu2000}. They do not imply universal convergence of an arbitrary transformer to a minimum. A perfectly trained transformer under a resource deficit will be considered separately.

\subsection{Recognition of the hierarchy of nested semantic patterns}
\label{p04:ladder}

This subsection compares the law of the language and the distribution of the trainable model. The semantic hierarchy and its interpretation are given in Subsection~\ref{p01:ladder} independently of the parameters of the model. First the distribution of the model on continuations and its variants of semantic units are introduced (Definition~\ref{p04:o6}), and it is proved how they are refined as the text is read (Lemma~\ref{p04:o6-refine}). Then Theorem~\ref{p04:ladder-L} estimates the divergence between the variants of the model and the variants of the language through the excess risk over the prefix.

Predicting symbol by symbol, the model assigns a probability to each continuation. The interpretation of a complete string, defined from the language, turns this distribution into probabilities of semantic units. In this way the model and the language are compared on the same units.

\begin{definition}[Model distribution and its variants]\label{p04:o6}
For $x\in\Xi$ we consider a finite autoregressive process that stops at the first $\mathrm{EOS}$ or upon reaching the total length $N$. The \emph{model distribution} on complete continuations of the prefix $x$ equals
\[
 Q_\theta^x(w)=\prod_{t=1}^{|w|}
 q_\theta(xw_1\ldots w_{t-1})(w_t).
\]
The \emph{variants of the model} at level $k$ are determined by the same interpretation as the variants of the language (Definition~\ref{p01:ladder-interpretation}):
\[
 r_x^{\theta,k}(\tau)=\sum_w Q_\theta^x(w)
 \kappa_k(\tau\mid xw).
\]
Here
\begin{itemize}
\item $w=w_1\ldots w_{|w|}$~--- a complete continuation of the prefix $x$;
\item $\tau$~--- a unit of level $k$ or the value $\bot$ ``outside the language'';
\item $\kappa_k(\tau\mid xw)$~--- the probability of the unit $\tau$ given the complete string $xw$;
\item $r_x^{\theta,k}(\tau)$~--- the probability with which a continuation generated by the model receives the interpretation $\tau$.
\end{itemize}
\end{definition}
The product of conditional probabilities corresponds to the usual autoregressive law \cite[Definition~2.1]{ltint-training-du2023}. For a finite horizon, a string of length $N$ without $\mathrm{EOS}$ is a separate terminal outcome that does not belong to the texts of the language. The last prediction is not replaced by a forced $\mathrm{EOS}$ and is not renormalized.

When the next symbol is read, the model distribution on continuations is restricted to the continuations consistent with it and normalized anew. The variants of the model are refined together with it.

\begin{lemma}[Refinement of the model distribution]\label{p04:o6-refine}
\begin{enumerate}
\item The model distribution $Q_\theta^x$ is normalized.
\item For an unfinished string $xa$ of positive language probability
\[
 Q_\theta^{xa}(w)=\frac{Q_\theta^x(aw)}{Q_\theta^x(a)},
\]
where the denominator is the probability that the generated continuation begins with the symbol $a$.
\item The variants of the model are refined upon continuation of the text by the rule of conditional restriction with normalization, and are consistent with respect to truncation of the hierarchy, including $\bot$.
\item At each level
\[
 q_\theta(x)(a)=\sum_\tau r_x^{\theta,k}(\tau)
 \rho_x^{\theta,k}(a\mid\tau),
\]
where $\rho_x^{\theta,k}(a\mid\tau)$~--- the conditional law of the next symbol given the interpretation $\tau$ in the joint law of generation and interpretation. Summands of zero mass are omitted.
\end{enumerate}
\end{lemma}
\begin{proof}
\textit{Item~1.} The mass of each unfinished node of the tree of continuations equals the sum of the masses of its children. The terminal leaves of the finite tree exhaust the probability.

\textit{Item~2} follows from the product of conditional probabilities and the prefix consistency, as in Proposition~\ref{p01:t28}.

\textit{Items~3 and~4.} To the joint law of generation and interpretation we apply Lemmas~\ref{p01:ya5} and~\ref{p01:ya6}. The consistency of the interpretation with truncation is given in Definition~\ref{p01:ladder-interpretation}.
\end{proof}
The interpretation of the variants of the model is specified from the language. The existence of an internal reader that computes it is not assumed here.

The excess risk over a prefix measures how far the predictions of the model diverge from the laws of the language on the prefix itself and on all its continuations. The following theorem shows that this quantity governs recognition at all levels of the hierarchy at once: if it is small compared with the probability of the prefix, then the probabilities of the semantic units of each level are close for the model and for the language.

\begin{theorem}[Recognition hierarchy]\label{p04:ladder-L}
Let $\theta$ be any admissible configuration, in particular the trained transformer $\theta_*$, and let $x\in\Xi$. Denote
\begin{itemize}
\item $P_x$~--- the law of the language on the complete continuations of the prefix $x$, extended by zero masses on terminal strings that are not texts of the language;
\item $\operatorname{TV}(p,q)=\tfrac12\sum|p-q|$~--- the total variation;
\item $r_x^k$~--- the variants of the language at level $k$ (Definition~\ref{p01:ladder-variants}).
\end{itemize}
Then the following statements hold.
\begin{enumerate}
\item \emph{Recognition estimates.} The following equality and estimates hold:
\begin{align}
 \operatorname{KL}(P_x\Vert Q_\theta^x)&=\frac{\Delta_x(\theta)}{P(x)},\label{p04:ladder-kl}\\
 \operatorname{TV}(P_x,Q_\theta^x)&\le
 \sqrt{\frac{\Delta_x(\theta)}{2P(x)}},\label{p04:ladder-tv}\\
 \operatorname{TV}(r_x^{\theta,k},r_x^k)&\le
 \sqrt{\frac{\Delta_x(\theta)}{2P(x)}}\quad\text{for each $k$}.\label{p04:ladder-sem}
\end{align}
\item \emph{Reliability.} If $r_x^k(\tau)\ge1-\varepsilon$, then
\[
 r_x^{\theta,k}(\tau)\ge1-\varepsilon-
 \sqrt{\frac{\Delta_x(\theta)}{2P(x)}}.
\]
\item \emph{Cost of divergence.} If at least at one level $k$ the distance $\operatorname{TV}(r_x^{\theta,k},r_x^k)$ is not less than $\tau_0$, then
\[
 \Delta_x(\theta)\ge 2P(x)\tau_0^2.
\]
\item \emph{Chain of nested units.} Let the prefixes $x_1\preceq\ldots\preceq x_L$ from $\Xi$ correspond to the completion of nested occurrences. Then
\[
 P(x_1)\ge\cdots\ge P(x_L),\qquad
 \Delta_{x_1}(\theta)\ge\cdots\ge\Delta_{x_L}(\theta).
\]
At each of these prefixes the estimates of Items~1--3 hold, and the variants of the model are refined by Lemma~\ref{p04:o6-refine}. Several nested occurrences may end at one prefix.
\end{enumerate}
\end{theorem}
The proof is given in Appendix~\ref{app:p04:ladder-L}. It uses the chain rule for relative entropy \cite[Sec.~2.4, Eq.~(4)]{ltint-training-hutter2003}, Pinsker's inequality \cite{ltint-training-fedotov2003,ltint-training-garling2007}, and the contraction of the total variation by a common stochastic kernel. No novelty is claimed for these general information-theoretic results.

The upper bound in~\eqref{p04:ladder-tv} and~\eqref{p04:ladder-sem} is less than one exactly when $\Delta_x(\theta)<2P(x)$. For a rare prefix even a small contribution to the total risk may turn out to be too large for these estimates to give a meaningful bound. For a given divergence of the variants, the lower bound on the contribution to the risk grows in proportion to the probability of the prefix.

For a small excess risk on the whole tree of continuations, the model distribution closely reproduces the probabilistic recognition of all declared levels. The ratio $\Delta_x/P(x)$ need not decrease as the text continues. A small error in a single position and the very fact of a local minimum do not guarantee a small excess risk over a prefix. In the next chapter this result is connected with the direction of the training signal and the repeated use of formed semantic units.

\subsection{Loss of information inside the computation}\label{c4:loss}

Theorem~\ref{p04:ladder-L} on the hierarchy of recognition concerns the prediction of the model. In this subsection we fix an intermediate boundary of the computation and determine whether a correct prediction can still be obtained at it. First we introduce the complete state at a complete live boundary and the prediction from it (Definition~\ref{c4:cut}), as well as the decomposition of the complete state over ports and the reader of the boundary (Definition~\ref{c4:r-port}). Then the excess of the logarithmic loss is divided into the loss of information, which the subsequent computation can no longer correct, and the reading error, which it introduces itself (Definition~\ref{c4:r-excess} and Theorem~\ref{c4:t90}). Proposition~\ref{c4:t60} describes a boundary without loss of information, Corollary~\ref{c4:a2} describes the transfer of the loss to the next boundary, and Proposition~\ref{c4:alg-C3} and Theorem~\ref{c4:alg-E1} describe the spread of responses over different realizations of one semantic object. Subsubsection~\ref{c4:score} describes the response of the prediction to a small change of the argument.

To speak about the loss of information inside the computation, we must state what exactly the computation passes on at a given place. This is the complete state at a complete live boundary (Definition~\ref{ltint:p00:boundary}), that is, all the live arguments that the already executed part of the computation passes to the remaining part. The prediction of the model after the boundary depends only on this state and on the known context. The following definition makes the prefix of the text, the context, and the complete state random variables and fixes the levels of detail at which the continuation is observed.

\begin{definition}[Complete state and the prediction from it]\label{c4:cut}
Let
\begin{itemize}
\item $X$~--- be the random prefix of the text, which ranges over a finite domain of prefixes of positive mass (Subsection~\ref{p04:training});
\item $Y$~--- be the predicted continuation;
\item $C$~--- be the known context, for example a text context of Definition~\ref{p01:d18}.
\end{itemize}
Fix a complete live boundary of the computation (Definition~\ref{ltint:p00:boundary}) and denote by $Z$ the complete state at it, that is, the collection of all live arguments from the already executed part of the computation. In particular, it includes the keys and values used later, the residual connections, and every bypass branch. For fixed parameters the model produces from this state and the context a prediction~--- the distribution $q_Z^C$ on continuations.

Also fix a hierarchy of observations of the continuation $C_0,\ldots,C_m$ (Definition~\ref{p01:d19}), in which the last observation is the continuation itself, $C_m=Y$. The initial observation is constant, and each subsequent one determines the previous one. The external context $C$ is fixed separately from this sequence.
\end{definition}

The complete live boundary and the complete state are understood in the sense of Definition~\ref{ltint:p00:boundary}. The causality of the steps is given by Definition~\ref{ltint:p00:causality}, and prefix consistency by Definition~\ref{ltint:p00:prefix}. Here the representation of the complete state is fixed for the trained instance.

\begin{example}
In an ordinary transformer it is convenient to draw the boundary between two blocks. Then $Z$ consists of the hidden states of all positions of the prefix after the first of them, and, when the text is generated with a cache, also of the cache of keys and values. The simplest hierarchy of observations has $m=2$: first it becomes known to which class the continuation belongs, then the continuation itself becomes known.
\end{example}

The complete state is made up of the values that different operations pass to each other. To say which parts of the state carry the needed difference, we give names to the places where values are passed. The part of the computation after the boundary receives the complete state and produces the prediction; it is also convenient to name it separately.

\begin{definition}[Ports of the boundary and the reader of the boundary]\label{c4:r-port}
A port and a message are defined in Definitions~\ref{p03b:d-probes} and~\ref{p03b:d-homogeneous}: a port is a place of the computation graph (Definition~\ref{ltint:p00:f01}) at which the result of an operator is taken, and a message is a value passed along an arrow of the graph. The \emph{message of a port} is the value taken at this port and passed to the following operations. The complete state at a complete live boundary is the collection of the messages of its ports:
\[
 Z=(z_e)_{e\in E},
\]
where $E$ is the set of ports of the boundary and $z_e$ is the message of the port~$e$.

A reader is defined in Definition~\ref{p03a:d4} as an actual reading operator. The \emph{reader} of a complete live boundary is the special case of a reader that consists of the entire part of the computation after the boundary together with the output readout (Definition~\ref{ltint:p00:f13}). The reader of the boundary receives the complete state and possibly other arguments and produces the prediction. The map that it computes is a reading in the sense of Definition~\ref{p03b:d-probes}.
\end{definition}

It is convenient to measure the error of a prediction by the relative entropy between the true continuation law and the prediction of the model. The following definition fixes the true law and this measure of discrepancy.

\begin{definition}[True continuation law and relative entropy]\label{c4:r-info}
The true continuation law for a given prefix and context is denoted
\[
 p_x^c=P(Y\in\cdot\mid X=x,C=c).
\]
For probability distributions $p,q$ on a common finite set the \emph{relative entropy} is
\[
 D(p\|q)=\sum_{y:p(y)>0}p(y)\ln\frac{p(y)}{q(y)}.
\]
\end{definition}

Logarithms are natural. In sums over the true distribution we omit events of zero mass. If $q(y)=0<p(y)$, the loss is infinite. In formulas with differences of finite losses it is assumed that the model probabilities are positive on the true support. The quantities $H$ and $I$ denote entropy and mutual information. We use the chain rules for relative entropy and information \cite[Ch.~2]{p01-cover2006}.

If a prediction is built from a part of the available information, its error can be divided into the loss of information and the error of the prediction itself given the remaining data. Such a division is studied in the theory of proper loss functions \cite[Secs.~2--3]{c4-broecker} and in the grouping of predictions \cite[Lemma~4.1]{c4-perez}. Charpentier and Fernandes Machado \cite[Thm.~2.2, Cor.~2.8]{c4-charpentier} give a decomposition for nested information sets. For deterministic encoding such a decomposition of the excess logarithmic loss is given by Silva et al. \cite[Thm.~7, Eq.~(32)]{g10-silva2024}. Chedid \cite[Sec.~7.4, Eq.~(22)]{p03b-chedid2026} applies an analogous decomposition to attention under additional assumptions of the probabilistic model. In Wang and Dai \cite[Sec.~III, Thm.~3]{g10-wang-dai2026} the prediction error is further divided into the error of the family of predictors and the error of the chosen predictor. Below the known decomposition is used for the complete state at a complete live boundary and for each level of the hierarchy of observations.

A prediction from the complete state falls short of the true law for two reasons: the complete state may have lost information about the prefix, and the reader may have used the remaining information inaccurately. The following definition introduces the total excess loss and its shares at the separate levels of the hierarchy of observations.

\begin{definition}[Excess loss and its components]\label{c4:r-excess}
The \emph{excess of the logarithmic loss} at a complete live boundary is the quantity
\[
 \Delta=\mathbb E D(p_X^C\|q_Z^C),
\]
that is, the amount by which the mean logarithmic loss of the prediction $q_Z^C$ exceeds the conditional entropy $H(Y\mid X,C)$. The prediction from the complete state is called \emph{exact} if $\Delta=0$.

Now let the complete state at the complete live boundary with number~$l$ be deterministic, $Z_l=f_l(X)$, and let the context be fixed. We introduce
\begin{align*}
 \Delta_j&=\mathbb E\ln
 \frac{P(C_j\mid X,C_{j-1})}{q_l(C_j\mid Z_l,C_{j-1})},\\
 I_{j,l}&=I(C_j;X\mid Z_l,C_{j-1}),\\
 E_{j,l}&=\mathbb E\ln
 \frac{P(C_j\mid Z_l,C_{j-1})}{q_l(C_j\mid Z_l,C_{j-1})}.
\end{align*}
Here
\begin{itemize}
\item $q_l$~--- is the prediction of the reader of the boundary~$l$; on the events $C_j$ it denotes the conditional distribution induced by the prediction of the continuation;
\item $\Delta_j$~--- is the excess loss at the level~$j$ of the hierarchy of observations;
\item $I_{j,l}$~--- is the \emph{loss of information} at the level~$j$: the information about the prefix that is needed for the observation $C_j$ and lost by the complete state $Z_l$;
\item $E_{j,l}$~--- is the \emph{reading error} at the level~$j$: the shortfall of the prediction $q_l$ relative to the conditional law given the information that has been preserved.
\end{itemize}
\end{definition}

The following theorem shows that the excess loss is made up of exactly these two components, both at each level and in total.

\begin{theorem}[Two components of the error]\label{c4:t90}
Let $Y$ and $Z$ be conditionally independent given $X,C$.
\begin{enumerate}
\item The excess loss decomposes into the loss of information and the reading error:
\begin{equation}\label{c4:a1-t60-26-1-}
 \Delta=I(Y;X\mid Z,C)+
 \mathbb E D\bigl(P(Y\in\cdot\mid Z,C)\|q_Z^C\bigr).
\end{equation}
\item For a deterministic complete state $Z_l=f_l(X)$ with a fixed context
\[
 \Delta=\sum_{j=1}^m\Delta_j,\qquad
 \Delta_j=I_{j,l}+E_{j,l}.
\]
\item All summands in items~1 and~2 are nonnegative.
\item The first part of $\Delta_j$ is unavoidable under any reading of the boundary. The second part vanishes under exact calibration on the attained values of the boundary, that is, when on them the prediction $q_l$ coincides with the conditional law $P(C_j\mid Z_l,C_{j-1})$.
\end{enumerate}
\end{theorem}
\begin{proof}
\textit{Item~1.} In Theorem~2.2 of~\cite{c4-charpentier} take
$\mathcal A=\sigma(Z,C)$, $\mathcal B=\sigma(X,Z,C)$ and the prediction
$q_Z^C$. The best predictions given this information are respectively
$P(Y\in\cdot\mid Z,C)$ and $p_X^C$. The second equality uses
conditional independence. For the logarithmic loss the difference
of the corresponding conditional entropies equals $I(Y;X\mid Z,C)$
\cite[Cor.~2.8]{c4-charpentier}.
Subtracting $H(Y\mid X,C)$, we obtain~\eqref{c4:a1-t60-26-1-}.

\textit{Item~2.} For a fixed context we apply the same decomposition to the prediction of
$C_j$. We include $C_{j-1}$ in both information sets and obtain
$\Delta_j=I_{j,l}+E_{j,l}$. Since $C_0$ is constant and $C_m=Y$,
the product of the successive conditional probabilities equals the probability
of the complete continuation. Hence summation over $j$ gives $\Delta$.

\textit{Items~3 and~4.} Conditional mutual information and mean relative entropy are nonnegative. The quantity $I_{j,l}$ does not depend on the prediction $q_l$, while $E_{j,l}$ is the mean relative entropy between $P(C_j\mid Z_l,C_{j-1})$ and the prediction $q_l$, and it vanishes when they coincide on the attained values.
\end{proof}

We pass to the predictive factor $\mathsf S$ from
Definition~\ref{p01:d25} and Proposition~\ref{p01:t36}.
Its value determines the entire family of distributions $p_x^c$.
This makes it possible to bound the probability of an error in recovering $\mathsf S$
from a single boundary simultaneously for all contexts. For this we need a measure of the separation of the classes and the error probability itself.

\begin{definition}[Separation of classes and recovery error]\label{c4:r-separation}
Let the context $C$ have a positive distribution $\nu$ on the set of contexts, and let $n$ be the number of attained classes of $\mathsf S$, that is, of attained values of the predictive factor, $n\ge2$. Put
\begin{align*}
 d^2&=\min_{s\ne t}\sum_c\nu(c)\|p_s^c-p_t^c\|_2^2,\\
 \pi_s&=P(\mathsf S=s\mid Z),\\
 P_e&=\mathbb E(1-\max_s\pi_s).
\end{align*}
Here
\begin{itemize}
\item $p_s^c$~--- is the continuation law common to the class $s$ in the context $c$;
\item $d$~--- is the smallest root-mean-square distance between the families of laws $(p_s^c)_c$ of two different classes;
\item $\pi_s$~--- is the conditional probability of the class $s$ given the observed boundary;
\item $P_e$~--- is the smallest error probability in recovering the class.
\end{itemize}
By $h(t)=-t\ln t-(1-t)\ln(1-t)$ with continuous extension at the endpoints we denote the binary entropy.
\end{definition}

\begin{proposition}[Sufficient boundary]\label{c4:t60}
Under the conditions of Theorem~\ref{c4:t90}, let $C$ be independent of $(X,Z)$
and have a positive distribution $\nu$ on the set of contexts.
\begin{enumerate}
\item The equality $\Delta=0$ is equivalent to the fulfillment of two conditions:
\begin{enumerate}
\item the factor $\mathsf S$ is determined by $Z$ almost surely;
\item for every attained $(z,c)$ the model produces the true
conditional law given these data.
\end{enumerate}
\item Always
\[
 I(X;Z)=H(\mathsf S)-H(\mathsf S\mid Z)+I(X;Z\mid\mathsf S).
\]
\item If the prediction is exact, then $I(X;Z)\ge H(\mathsf S)$.
\item If the prediction is exact and the boundary is deterministic,
then $H(Z)=H(\mathsf S)+H(Z\mid\mathsf S)$, and when the entropies are equal
the partitions by $Z$ and $\mathsf S$ coincide on the support.
\item If $n\ge2$, then $d^2>0$ and
\begin{equation}\label{c4:bayes}
 \Delta\ \ge\ \frac{d^2}2\,\mathbb E\left(1-\sum_s\pi_s^2\right)
 \ \ge\ \frac{d^2}2 P_e .
\end{equation}
\item In particular,
\[
 H(\mathsf S\mid Z)\le h(e)+e\ln(n-1),\qquad
 e=\min\{2\Delta/d^2,1-1/n\}.
\]
\end{enumerate}
\end{proposition}
\begin{proof}
\textit{Item~1.} With zero loss on every positive pair $(x,z)$
the distributions $p_x^c$ coincide with $q_z^c$ for all $c$, since every
context has positive conditional weight. This gives both conditions.
The converse follows from the constancy of $p_x^c$ on each fiber.

\textit{Item~2.} For the identity on information we decompose $I((X,\mathsf S);Z)$, taking into account
that $\mathsf S$ is determined by $X$.

\textit{Items~3 and~4.} For an exact prediction, by item~1 we have $H(\mathsf S\mid Z)=0$, and item~3 follows from item~2. For an exact prediction and a deterministic
boundary we apply the chain rule to $H(Z,\mathsf S)$.

\textit{Item~5.} Distinct classes differ in at least one context, whence $d^2>0$.
Fix $z,c$. By Pinsker's inequality
\cite{ltint-training-fedotov2003}
$D(p\|q)\ge\|p-q\|_1^2/2$. Since the coordinates of $p-q$ sum to zero, the positive and negative parts have the same mass $a=\|p-q\|_1/2$. The sum of squares of each part does not exceed $a^2$. Therefore
\[
 \|p-q\|_2^2\leq \tfrac12\|p-q\|_1^2\leq D(p\|q).
\]
The mean squared distance to $q_z^c$ is minimal when the center
$\bar p=\sum_s\pi_s p_s^c$ is chosen. Expanding the scalar products, we obtain
\[
 \sum_s\pi_s\|p_s^c-\bar p\|_2^2
 =\frac12\sum_{s,t}\pi_s\pi_t\|p_s^c-p_t^c\|_2^2 .
\]
Averaging over $c$ and $z$ gives the first estimate of~\eqref{c4:bayes}.
For the second it suffices that $\sum_s\pi_s^2\le\max_s\pi_s$.

\textit{Item~6.} We apply Fano's inequality \cite[Sec.~2.10]{p01-cover2006}
to the rule of the largest conditional probability. Since $\max_s\pi_s\ge1/n$
and $h(t)+t\ln(n-1)$ increases up to $1-1/n$, in the right-hand side one can
replace $P_e$ by $e$.
\end{proof}

For a single class the conditional entropy and the error are zero.
If the boundary is random and the prediction is exact, the equality $I(X;Z)=H(\mathsf S)$
does not mean that $Z$ coincides with $\mathsf S$: for example, it holds
for $Z=(\mathsf S,N')$ with independent noise $N'$.
The question of the realization of such a code by the operators of the model remains separate.

If between two successive boundaries the computation receives no new external arguments, then the next complete state is a function of the previous one and can only lose information about the prefix. The corollary shows that the loss of information grows by exactly as much as the reading error decreases.

\begin{corollary}[Transfer of the loss]\label{c4:a2}
Consider two successive complete live boundaries of one computation
with one and the same final prediction. If $Z_{l+1}=F_l(Z_l)$ and there are no new external
arguments between the boundaries, then
\[
 I_{j,l+1}-I_{j,l}
 =I(C_j;Z_l\mid Z_{l+1},C_{j-1})
 =E_{j,l}-E_{j,l+1}\ge0 .
\]
\end{corollary}
\begin{proof}
Given $Z_{l+1}$ and $C_{j-1}$ we decompose the mutual information
between $C_j$ and the pair $(X,Z_l)$ in two ways. Both complete states are determined by $X$,
and the next one is determined by the previous one. This gives the first equality.
The second follows from the invariance of $\Delta_j$.
\end{proof}
Parts of one computation are compared at unchanged weights.

Theorem~\ref{c4:t90} concerns the loss of information at a complete live boundary. For different realizations of one joint semantic object a different question arises: how much do their actual responses differ, even if the mean prediction of the class is correct. To pose it, we must name the realizations, the measure on them, and the signatures that are compared.

\begin{definition}[Catalog of realizations and functional variability]\label{c4:r-realizations}
\emph{Natural} are the inputs of positive mass under the law of the language, as well as the states and responses that the instance computes on them without intervention. The states and responses obtained after an intervention (Definition~\ref{ltint:p00:f11}) are called \emph{altered}. The natural states form the natural domain of Definition~\ref{p03b:d-residual}.

A \emph{joint semantic object} is a semantic object formed jointly by several roles, for example the class of the result of the first constructor (Definition~\ref{p01:d27}). A \emph{semantic label} is a function of the input that is given by the law of the language independently of the model. A semantic label is called \emph{sufficient} for an observation if the true law of this observation on the input depends only on its value, and \emph{joint} if its value is a joint semantic object. The \emph{realizations} of a value of the label are the different inputs with this value, for example different texts with one content.

A \emph{catalog} is a finite set of inputs, called rows, with a measure that is fixed before the responses of the model are evaluated. A catalog is called \emph{natural} if its rows are natural inputs with positive weights.

Let $S$ be an independently given sufficient joint semantic label of the target observation together with the necessary context. Put
\[
 \bar Q(S)=\mathbb E_\nu[Q\mid S],
\]
where
\begin{itemize}
\item $\nu$~--- is the measure of realizations in the catalog, fixed before the responses are evaluated;
\item $P(S)$~--- is the \emph{true signature} of the value $S$, that is, the collection of the true laws of the target observation (a signature in the sense of Definition~\ref{p01:d16});
\item $Q$~--- is the \emph{comparable actual signature} of a row, that is, the collection of the laws that the model produces for the same observation on this row;
\item $\bar Q(S)$~--- is the mean actual signature of the realizations of one value $S$.
\end{itemize}
Refusals and unknown rows have a separate status and are not included in the comparable part of the catalog. The \emph{functional variability} of realizations is the quantity $\mathbb E_\nu\|Q-\bar Q(S)\|^2$.
\end{definition}

\begin{example}
Let the content ``object~$1$'' be expressed by two phrases with different word order, and let each enter the catalog with weight $1/2$. If the model produces identical continuation laws on them, the functional variability of this value of the label is zero, however much the hidden states on the two phrases differ.
\end{example}

\begin{proposition}[Functional variability of realizations]\label{c4:alg-C3}
For the comparable part of the catalog
\begin{enumerate}
\item the squared error of the actual signature decomposes into the error of the mean and the functional variability:
\begin{equation}\label{c4:alg-C3-eq}
 \mathbb E_\nu\|Q-P(S)\|^2
 =\mathbb E_\nu\|\bar Q(S)-P(S)\|^2
   +\mathbb E_\nu\|Q-\bar Q(S)\|^2;
\end{equation}
\item for two conditionally independent statistical samples $Q,Q'$ of realizations of the same $S$
\begin{equation}\label{c4:alg-C4}
 \mathbb E[\|Q-Q'\|^2\mid S]
 =2\mathbb E[\|Q-\bar Q(S)\|^2\mid S].
\end{equation}
\end{enumerate}
\end{proposition}
\begin{proof}
\textit{Item~1.} We expand the square with respect to $\bar Q$. The cross term vanishes after conditional averaging.

\textit{Item~2.} The equality is obtained by the same expansion for two samples with the same conditional law.
\end{proof}
The conditional independence of the samples does not mean the independence of the components of the computation inside the transformer. Their comparison becomes a causal experiment only when the corresponding substitution is admissible. The spread of physical states by itself does not enter into~\eqref{c4:alg-C3-eq}; nor does the entropy of the true probabilistic meaning.

On a natural catalog the same functional variability is bounded by the natural risk. The following definition introduces the three quantities that Theorem~\ref{c4:alg-E1} compares.

\begin{definition}[Natural risk and spread of responses]\label{c4:r-natural-risk}
Let on a natural catalog with weights $w_x>0$ a sufficient joint semantic label $s(x)$ of the law of the given observation be given. Denote
\begin{align*}
 L_N&=\sum_x w_x D_{\rm KL}(p_{s(x)}\|q_x),\\
 V_N&=\sum_x w_x\|q_x-\bar q_{s(x)}\|^2,\\
 D_N&=\sum_x w_x\|q_x-p_{s(x)}\|^2 ,
\end{align*}
where
\begin{itemize}
\item $p_s$~--- is the true law of the observation at the value $s$ of the label;
\item $q_x$~--- is the actual prediction on the row $x$;
\item $\bar q_s$~--- is the conditional mean of $q_x$ given $s(x)=s$, and $w_s$ is the mass of the class $s$;
\item $D_{\rm KL}$~--- is the relative entropy $D$ of Definition~\ref{c4:r-info};
\item $L_N$~--- is the \emph{natural excess risk};
\item $V_N$~--- is the \emph{natural functional variability};
\item $D_N$~--- is the \emph{natural squared error}.
\end{itemize}
\end{definition}

\begin{theorem}[Expected risk and consistency of functional responses]\label{c4:alg-E1}
Under the conditions of Definition~\ref{c4:r-natural-risk}
\begin{enumerate}
\item the natural squared error is bounded by twice the natural excess risk:
\begin{equation}\label{c4:alg-E1-eq}
 V_N\leq D_N=V_N+\sum_s w_s\|\bar q_s-p_s\|^2
 \leq 2L_N;
\end{equation}
\item for any fixed measure $\lambda$ of comparable natural pairs with a common label $s$, whose marginals are dominated by $c_1w$ and $c_2w$,
\begin{equation}\label{c4:alg-E2}
 \mathbb E_\lambda\|q_x-q_y\|^2
 \leq 2(c_1+c_2)V_N\leq4(c_1+c_2)L_N;
\end{equation}
\item if the measure of the natural tests themselves satisfies $\nu_M\leq cw$, then
\begin{equation}\label{c4:alg-E3}
 \mathbb E_{\nu_M}\|q_x-p_{s(x)}\|^2\leq 2cL_N.
\end{equation}
\end{enumerate}
\end{theorem}
\begin{proof}
\textit{Item~1.} The equality follows from~\eqref{c4:alg-C3-eq}, and the estimate from Pinsker's inequality for each natural prediction.

\textit{Item~2.} For a pair we add and subtract $\bar q_s$ and apply $\|a+b\|^2\leq2(\|a\|^2+\|b\|^2)$, then the domination of the marginals.

\textit{Item~3.} The bound follows directly from the domination of the natural weights.
\end{proof}
For conditionally independent samples with a common natural label the exact mean equals $2V_N$ by~\eqref{c4:alg-C4}. For several comparable laws the estimates are summed with weights given in advance. In the case of finite continuations the risk is taken by Theorem~\ref{p04:ladder-L}, including the necessary conditional masses. If the hidden joint law is not determined by the natural observations used, its recovery from the NLL does not follow. Therefore it is precisely the naturally covered functional variability, and not the variability of the physical carriers, that is controlled by the first summand of the future defect.

\subsubsection{Sensitivity to the refinement of the observation}\label{c4:score}
The preservation of information on the set of natural inputs does not yet describe
the response of the prediction to a change of the message. Here this response is considered
to first order: score functions are introduced (Definition~\ref{c4:score-def}), the Fisher information is decomposed over the levels of the hierarchy of observations (Proposition~\ref{c4:t91}), and this decomposition is transferred along an actual transition between boundaries (Corollary~\ref{c4:t92}).

A score function shows how the logarithm of the probability of an observed outcome changes under a small shift of the argument of the prediction; in mathematical statistics it is called the score function. The mean square of the score function~--- the Fisher information~--- measures how well the outcomes distinguish close values of the argument.

\begin{definition}[Score function]\label{c4:score-def}
Let on an open domain of arguments $z$ the law $Q_z$ be positive
and differentiable. The argument may be the parameters, the complete state,
or the message of a single port with the other inputs fixed.
For a direction $v$ we put
\begin{align*}
 s(v)&=\partial_v\ln Q_z(Y),\\
 s_j(v)&=\partial_v\ln Q_z(C_j\mid C_{j-1}),\\
 \Pi_j f&=\mathbb E_{Q_z}[f\mid C_j],\qquad D_j=\Pi_j-\Pi_{j-1}.
\end{align*}
The operators $\Pi_j$ act in $L^2(Q_z)$. Denote by $K_j$
the set of directions that preserve the law of $C_j$ to first order.
Here
\begin{itemize}
\item $Q_z$~--- is the continuation law that the reader produces at the argument $z$;
\item $v$~--- is a direction in the space of arguments;
\item $s(v)$~--- is the \emph{score function} of the complete continuation;
\item $s_j(v)$~--- is the score function of the level $j$ of the hierarchy of observations;
\item $\Pi_j$~--- is the conditional mean given the known observation $C_j$, an orthogonal projector in $L^2(Q_z)$;
\item $D_j$~--- is the increment of the projector between the levels $j-1$ and $j$.
\end{itemize}
\end{definition}

The following proposition decomposes the Fisher information into a sum of contributions of the levels. The contribution of the level $j$ accounts only for what the observation $C_j$ adds to $C_{j-1}$.

\begin{proposition}[Decomposition of the Fisher information]\label{c4:t91}
For nested observations
\begin{enumerate}
\item the following equalities hold:
\begin{align*}
 s_j(v)&=D_js(v),\\
 \mathcal I(v,w)&=\mathbb E_{Q_z}s(v)s(w)
                 =\sum_{j=1}^m\mathcal I_j(v,w),\\
 \mathcal I_j(v,w)&=\mathbb E_{Q_z}s_j(v)s_j(w),\\
 K_j&=\bigcap_{i\le j}\ker\mathcal I_i ;
\end{align*}
\item the form $\mathcal I_j$ is positive definite on $K_{j-1}/K_j$;
\item for the true law $P$
\[
 D_v\mathbb E_P[-\log Q_z(Y)]=-\sum_j\mathbb E_P s_j(v);
\]
\item at a point where $P=Q_z$, for a twice continuously differentiable
law $Q_z$ the Hessian of the risk of level $j$ equals $\mathcal I_j$.
\end{enumerate}
In the differentiation in items~3 and~4 the true law $P$ is fixed. Here $\mathcal I$ is the Fisher information and $\mathcal I_j$ is its contribution of the level $j$.
\end{proposition}
\begin{proof}
\textit{Item~1.} Differentiating the finite sum of probabilities inside a class and dividing
by its mass, we obtain $\partial_v\ln Q_z(C_j)=\Pi_j s(v)$.
We subtract the expression for the parent class. By normalization $\Pi_0s=0$,
and $\Pi_ms=s$. The differences of nested orthogonal projectors have pairwise
orthogonal images. Hence the decomposition and the description of the kernels.

\textit{Item~2.} On $K_{j-1}$ the kernel of the next form equals $K_j$.

\textit{Item~3.} The formula for the derivative follows from the chain rule.

\textit{Item~4.} For the Hessian
we differentiate twice the sum of conditional probabilities inside each
parent class. On average the term with the second derivative of the probability
vanishes, and the product of score functions remains.
This is a conditional version of the chain rule for the Fisher information
\cite[Thms.~5--6]{c4-zegers}.
\end{proof}

If two computations are connected by a smooth transition $F$ and produce identical laws, then the decomposition of the Fisher information is transferred along the differential of the transition.

\begin{corollary}[Transfer along an actual transition]\label{c4:t92}
Let $z'=F(z)$ and $Q_z^{\,1}=Q_{F(z)}^{\,2}$ in a neighborhood of the point.
\begin{enumerate}
\item The forms and the kernels of the levels are connected by the equalities
\begin{align*}
 \mathcal I_j^{\,1}(v,w)
 &=\mathcal I_j^{\,2}(DF_zv,DF_zw),\\
 K_j^{\,1}&=(DF_z)^{-1}K_j^{\,2}.
\end{align*}
\item At each level $[v]\mapsto[DF_zv]$ defines an isometric embedding
of the corresponding quotient spaces.
\item For successive transitions
these embeddings are compatible with the composition.
\end{enumerate}
\end{corollary}
\begin{proof}
\textit{Item~1.} We apply the chain rule to each conditional law.
The second equality follows from the first by the description of the kernels.

\textit{Item~2.} The preimage of $K_j^{\,2}$ in $K_{j-1}^{\,1}$ is exactly $K_j^{\,1}$,
which gives injectivity.

\textit{Item~3.} The composition follows from the rule of differentiation
of a composite function.
\end{proof}

The orthogonality here refers to functions of the observations.
Gradients with respect to the same weights may be non-orthogonal.
Under a smooth invertible change of coordinates one should transform
the reading law as well. Then the embedding becomes an isomorphism.

\subsection{Which differences the boundary must transmit}\label{c4:ports}

Two phrases that require different predictions must receive different complete states at a complete live boundary: given the same state, the reader will produce the same response. In this subsection we compute the smallest price of such a coincidence (Definition~\ref{c4:price} and Theorem~\ref{c4:a3}) and derive how many classes are recovered from the response (Corollary~\ref{c4:a3-b7}). Then the complete state is decomposed over ports, and the sets of ports that preserve the necessary differences are found (Definition~\ref{c4:r-diff} and Theorem~\ref{c4:t93}). Proposition~\ref{c4:t104} gives conditions under which computational contexts preserve semantic operations.

If two prefixes with different laws of the observation receive a common prediction, then at least one of them is predicted incorrectly. The smallest weighted price of such an error is called the merging cost; it depends only on the law of the language.

\begin{definition}[Merging cost]\label{c4:price}
Fix a context and an observation $C_j$. The weights below include
the contribution of the chosen context to the risk. If the risk is conditional, we use
conditional weights. For two prefixes $x,x'$ with masses
$a,b>0$ let the laws of the observation be $p,p'$. We introduce
\begin{align*}
 m&=\frac{ap+bp'}{a+b},\\
 J_j(x,x')&=aD(p\|m)+bD(p'\|m).
\end{align*}
Here
\begin{itemize}
\item $a,b$~--- are the masses of the prefixes $x,x'$;
\item $p,p'$~--- are the true laws of the observation $C_j$ after $x$ and after $x'$;
\item $m$~--- is their mixture with the weights of the prefixes;
\item $J_j(x,x')$~--- is the \emph{merging cost} of the prefixes $x,x'$ at the level~$j$.
\end{itemize}
\end{definition}

The merging cost is the weighted Jensen--Shannon divergence with the factor $a+b$
\cite{p03b-lin1991}. In the method of the agglomerative information
bottleneck such a quantity measures the decrease of information
upon merging two classes \cite[Sec.~2]{c4-slonim}.

\begin{example}
Let $a=b=1/2$, $p=(1,0)$ and $p'=(0,1)$. Then $m=(1/2,1/2)$, each of the summands $aD(p\|m)$ and $bD(p'\|m)$ equals $(\ln2)/2$, and the merging cost equals $\ln2$. If instead $p=p'$, then $m=p$ and the merging cost is zero.
\end{example}

The following theorem shows that the merging cost bounds the excess loss from below if two prefixes receive a common prediction, and bounds the distance between their complete states from below if the prediction depends smoothly on the state.

\begin{theorem}[Obstruction to merging]\label{c4:a3}
\begin{enumerate}
\item If the actual prediction of the observation at $x,x'$ is one and the same, then
\[
 \Delta\ge\sum_{i\le j}\Delta_i\ge J_j(x,x').
\]
\item Therefore, if $\Delta<J_j(x,x')$, the prefixes $x,x'$ receive different complete states at every
complete live boundary through which the given prediction is computed.
\item Let the predictions $q,q'$ be different, and suppose that on the domain under consideration
for every outcome $y$ of the observation
\[
 |\ln q(y\mid z)-\ln q(y\mid z')|\le\Lambda\|z-z'\|.
\]
Then for $\Lambda>0$
\[
 \|Z(x)-Z(x')\|\ge
 \frac{\max\{0,J_j(x,x')-\Delta\}}{\min\{a,b\}\Lambda}.
\]
\end{enumerate}
Here $q(\cdot\mid z)$ is the prediction of the reader at the complete state $z$, and $Z(x)$ is the complete state after the prefix $x$.
\end{theorem}
\begin{proof}
\textit{Items~1 and~2.} For a common response $r$ the exact price of the two summands equals
\[
 aD(p\|r)+bD(p'\|r)=J_j(x,x')+(a+b)D(m\|r).
\]
Indeed, upon subtracting $J_j$ the coefficient of
$\ln(m(y)/r(y))$ equals $(a+b)m(y)$. Both summands on the left enter
the excess risk of the accumulated observation. The others are nonnegative.
The minimum over all common responses is attained at $r=m$. The realizability
of this response by the given profile requires a separate check.

\textit{Item~3.} For different responses we replace $q'$ by $q$. The price of the pair increases
by at most $b\Lambda\|Z(x)-Z(x')\|$. The reverse replacement gives
the same result with the coefficient $a$. We take the smaller of the two
upper bounds of the increment. For $\Lambda=0$ the predictions coincide
and item~1 applies.
\end{proof}

We relate this estimate to the observation of the output at a given boundary (Definition~\ref{p03b:b7-domain}) and to extraction on the whole domain (Theorem~\ref{p03b:b7-factor}). In these statements one label admits several
realizations, and one response can occur for different labels.

\begin{corollary}[Number of recoverable classes]\label{c4:a3-b7}
Let $I(x)$ be the label in the sense of Definition~\ref{p03b:b7-domain}, $f(I(x))$ the required class, and $O(x)$ the
set of possible observable responses. We consider only the
attained labels and classes. For each pair of realizations with different
required classes suppose a number $J(x,x')$ is known for which
both conditions hold:
\begin{align*}
 O(x)\cap O(x')\ne\varnothing &\ \Longrightarrow\ \Delta\ge J(x,x'),\\
 \Delta &<J(x,x').
\end{align*}
Then
\begin{enumerate}
\item the class is recoverable from the response;
\item the number of classes does not exceed
the number of components of the overlap graph of the responses of the labels (Theorem~\ref{p03b:b7-factor}).
\end{enumerate}
\end{corollary}
\begin{proof}
Let the sets of responses of two labels intersect. We choose realizations
of the labels with a common response. Different classes would lead to a contradiction.
Consequently $f$ is constant on each edge and on each component.
We apply Theorem~\ref{p03b:b7-factor}; this gives both items.
\end{proof}

A component of the overlap graph may also link labels without a common response. For example, the chain of
responses $\{0\}$, $\{0,1\}$, $\{1\}$ links all three labels,
although the extreme labels have no common response.

For the exact observation of the model law one can take $J=J_j$
if different classes require different laws. If the label is the complete state of the boundary, one must first
establish the uniqueness of the true law on each set of
realizations of this label. It suffices to verify the strict bound of
Theorem~\ref{c4:a3} for each pair with different laws. For an observation with error
the price of the intersection of the sets of possible responses is needed. A prohibition
of equality of states alone is no longer sufficient
(Proposition~\ref{p03b:b7-precision}).

Now the complete state is decomposed into the messages of ports (Definition~\ref{c4:r-port}). For a pair of input configurations it matters at which ports their messages differ: only these ports can transmit the difference of the laws.

\begin{definition}[Distinguishing ports]\label{c4:r-diff}
Let $A$ be a finite domain of admissible configurations with positive
masses $\mu(a)$, and let $Z=(z_e)_{e\in E}$ be the complete state at a complete live boundary. We compare
configurations in one external context. Denote
\begin{align*}
 D(a,b)&=\{e\in E:z_e(a)\ne z_e(b)\},\\
 \delta_j(a,b)&=\operatorname{TV}\bigl(p_j(a),p_j(b)\bigr).
\end{align*}
Here
\begin{itemize}
\item $D(a,b)$~--- is the \emph{set of distinguishing ports} of the pair $a,b$, that is, the ports whose messages in these configurations are different;
\item $p_j(a)$ and $q_j(a)$~--- are the true and the actual laws
of the observation $C_j$ in the configuration $a$;
\item $\operatorname{TV}$~--- is the total variation distance, and $\delta_j(a,b)$ is the total variation distance between the true laws of the pair;
\item $\Delta$~--- is the mean excess risk on the given domain.
\end{itemize}
\end{definition}

\begin{example}
Let the complete state have two ports, and let the configurations $a,b$ differ only in the message of the first port. Then $D(a,b)=\{1\}$. If the true laws of the observation in $a$ and $b$ are different, then no set of ports that does not contain the first port determines the law $p_j$.
\end{example}

The following theorem describes the sets of ports from which the true law can be determined, and the sets that an exact prediction must read.

\begin{theorem}[Distinguishing sets of ports]\label{c4:t93}
Under the conditions of Definition~\ref{c4:r-diff}
\begin{enumerate}
\item The law $p_j$ is determined by the ports $S\subseteq E$ exactly
when $S$ intersects $D(a,b)$ for every pair with
$\delta_j(a,b)>0$.
\item If the actual prediction $q_j$ is computed from $S$, such an
intersection is mandatory for every pair with
$\delta_j(a,b)>\sqrt{\frac{\Delta}{2}\bigl(\frac1{\mu(a)}+\frac1{\mu(b)}\bigr)}$.
In particular, if such a pair satisfies the stated inequality and exactly one port differs, this port is necessary for every such set.
\item Let a finite separating system of contexts be given.
Let $d$ and $d_Q$ be the maxima over it of the total variation distances
between the corresponding true and actual predictions.
If $d=0$ exactly within semantic classes, $m$ is the smallest
positive $d$, and all local errors in total variation are at most
$\varepsilon<m/4$, then the threshold $m/2$ for $d_Q$ recovers these classes.
\end{enumerate}
\end{theorem}
\begin{proof}
\textit{Item~1.} Coincidence on $S$ is equivalent to $S$ not intersecting $D(a,b)$.
This proves the item, including the case of empty $D(a,b)$.

\textit{Item~2.} Denote the errors of the observation by $u=\operatorname{TV}(p_j(a),q_j(a))$ and $v=\operatorname{TV}(p_j(b),q_j(b))$. By Theorem~\ref{c4:t90} and Pinsker's inequality, for two different configurations we have
\[
 2\mu(a)u^2+2\mu(b)v^2\leq\Delta.
\]
By the weighted Cauchy--Schwarz inequality
\[
 u+v\leq\sqrt{\frac{\Delta}{2}
                 \left(\frac1{\mu(a)}+\frac1{\mu(b)}\right)} .
\]
Now from the triangle inequality we obtain
\[
 \operatorname{TV}\bigl(q_j(a),q_j(b)\bigr)\geq\delta_j(a,b)-u-v .
\]
A positive right-hand side excludes an identical input to the reader.

\textit{Item~3.} We have $|d_Q-d|\le 2\varepsilon$. Within a class $d_Q<m/2$,
between classes $d_Q>m/2$.
\end{proof}

For several contexts we compare pairs with the context indicated.
If all contexts act through one labeled port, with the other inputs the same
for the compared pair, the behavior factor of
this port is obtained. Without such a restriction the conclusion refers to the collection of
messages. From the intersection of sets it does not follow that every port
is used causally.

The external factor of Theorem~\ref{p01:t06} is given by the language. The following proposition states when the factor of the complete states by the responses of the readers coincides with it together with the operations. Here the \emph{standard reader} of a context is a reader (Definition~\ref{c4:r-port}) that computes the observation of this context by the original computation graph.

\begin{proposition}[When computational contexts preserve operations]
\label{c4:t104}
For each type consider the attained complete states $Z(x)$
and the corresponding external objects $s(x)$. Suppose that for every
permitted linguistic context there is a standard reader
which, with the other arguments fixed, on natural inputs
exactly reproduces the observation of this context, including definedness.
Assume that the external contexts separate the classes
of Theorem~\ref{p01:t06}.
\begin{enumerate}
\item The factor of the complete states by equality of the
responses of all the indicated readers is canonically identified with the external
factor on the attained domain.
\item If the actual operations on admissible tuples represent
the corresponding external operations and the system of readers is closed
under substitution of these operations, the identification preserves
the operations and their definedness.
\end{enumerate}
\end{proposition}
\begin{proof}
\textit{Item~1.} To the class $Z(x)$ we assign the class $s(x)$. Both equivalence relations
coincide on the indices $x$ by virtue of the exactness of all observations and the separation.
We obtain a well-defined bijection.

\textit{Item~2.} To verify an operation we replace one
argument by an equivalent one. The composition of the operation with any observing
reader is a permitted context of the argument. Its response
is preserved. Changing the arguments successively, we obtain the same class
of the result, including the case of undefinedness.
\end{proof}

For an incomplete set of readers only the corresponding
observational factor is distinguishable. From exactness over the full cache
the realization of each operation on a separate group of ports does not follow automatically.

\subsection{When a preserved difference affects the response}\label{c4:use}

In this subsection we determine when a difference preserved at a complete live boundary actually affects the response. We introduce the interaction projector (Definition~\ref{c4:joint}), the observation table of the reader (Definition~\ref{c4:r-table}), and the directional effect of the removal of a difference (Definition~\ref{c4:e115-e228-e236-45-1-}). Subsubsection~\ref{c4:budget} estimates the nonlinear part of the reading and gives sufficient conditions for the use of a difference (Theorems~\ref{c4:t171} and~\ref{c4:t172}). Subsubsection~\ref{c4:r-content} translates the prediction error into a content error, Subsubsection~\ref{c4:r-directions} considers the simultaneous removal of several directions, and Theorems~\ref{c4:alg-G2} and~\ref{c4:alg-G3} and Proposition~\ref{c4:alg-G5a} estimate the sensitivity to a joint group of data through the natural risk.

The removal of a difference is regarded as a structural intervention in the sense of Definition~\ref{ltint:p00:f11}, with the transfer of admissible operations according to Definition~\ref{ltint:p00:f12}. Its causal effect on the expected risk is established below and does not follow from the definition of the intervention.

Consider two successive operations. The first binds several
roles into one value. The second uses this value in a new context.
We single out the part of the response that depends jointly on the first binding and the context.
The admissibility conditions, the semantic classes, and the target observations are given
by the law of the language before any reference to the states of the model. The joint part of the response is singled out by the following projector.

\begin{definition}[Interaction projector]\label{c4:joint}
Let $x\in X$ and $c\in\mathcal C$ be independent, with laws $\mu,\nu$
positive on finite sets. We fix
\begin{itemize}
\item $H\subset L^2_0(\mu)$~--- the space of centered contrasts
of the first result, given externally, that is, the independent contrast space of Definition~\ref{p01:d27}; here $L^2_0(\mu)$ denotes the centered functions of the variable $x$;
\item $0\ne U\subseteq H$~--- the subspace under test;
\item $P_U$~--- the orthogonal projector onto $U$ in the variable $x$;
\item $P_{\mathcal C}^0$~--- subtraction of the mean over the context;
\item $Q_U=P_U\otimes P_{\mathcal C}^0$~--- the \emph{interaction projector}, that is, the projector onto the joint part.
\end{itemize}
On vector tables the projectors act coordinatewise.
For a conclusion about the appearance of a new binding we additionally require the orthogonality of
$H$ to all functions of each original role separately, that is, orthogonality to the functions of the separate roles in the sense of Definition~\ref{p01:d27}.
\end{definition}

\begin{example}
Let $x=(u,v)$ be a pair of independent equiprobable signs, let $H=U=\operatorname{span}\{\chi\}$ with $\chi=uv$, and let $\zeta$ be a function of the context with zero mean. For the table $\chi(x)\zeta(c)$ the projector $Q_U$ leaves it unchanged. For the table $u+\zeta(c)$ it gives zero: subtraction of the mean over the context leaves $\zeta(c)$, and this function is constant in $x$ and orthogonal to $\chi$.
\end{example}

Next, the complete state enters the reader together with arguments that depend only on the context. The responses of the reader on all pairs $(x,c)$ form a table, which is compared with the target given by the language.

\begin{definition}[Observation table of the reader]\label{c4:r-table}
Let at a complete live boundary the complete state $Z(x)=(Z_i(x))_i$ enter the reader
together with independent arguments $B(c)$. We write
\[
 G_c(z)=G(z,B(c)).
\]
All positions used, masks, and port types
are fixed. The \emph{observation table} is $Y(x,c)=G_c(Z(x))$,
and its \emph{external target} is the table $F_*(x,c)$ given by the law of the language. Here
\begin{itemize}
\item $Z_i(x)$~--- is the message of the port $i$ at the input $x$;
\item $B(c)$~--- are the arguments of the reader that depend only on the context;
\item $G$~--- is the reading (Definition~\ref{c4:r-port}), and $G_c$ is the reading at the context $c$.
\end{itemize}
Here and below the norms of tables
are taken in $L^2(\mu\otimes\nu)$, while the norms of ports and of values of the observation
are Euclidean. For tables without context $L^2(\mu)$ is used.
\end{definition}

Together with the change of coordinates, the metric and the intervention are transferred.

The removal of a difference replaces the complete state by its part orthogonal to the subspace under test. The directional effect measures how much the joint part of the response decreases after the removal, and it measures this along the joint part itself.

\begin{definition}[Directional effect]\label{c4:e115-e228-e236-45-1-}
Put $Z^-=(I-P_U)Z$, $\bar B=\mathbb E_\nu B$. The removal acts
simultaneously on all live arguments, including bypass branches.
Here and below, for the directional effect we assume that for
each $U$ under consideration all four computations
of Theorem~\ref{p03b:b6-3} are defined. Their mixed difference equals
\begin{align*}
 C_U(x,c)={}&G(Z(x),B(c))-G(Z^-(x),B(c))\\
             &-G(Z(x),\bar B)+G(Z^-(x),\bar B).
\end{align*}
Denote
\begin{align*}
 Y_U^-&=G_c(Z^-), & a_U&=\|Q_UY\|,\\
 a_{*U}&=\|Q_U F_*\|, & e&=\|Y-F_*\|.
\end{align*}
Here
\begin{itemize}
\item $Z^-$~--- is the complete state after the removal of the component $U$;
\item $\bar B$~--- is the mean over the context of the arguments $B$;
\item $C_U$~--- is the mixed difference of the four computations;
\item $Y_U^-$~--- is the observation table after the removal;
\item $a_U$ and $a_{*U}$~--- are the norms of the joint part of the response and of the target;
\item $e$~--- is the prediction error.
\end{itemize}
For $a_U>0$ the \emph{directional effect} is
\begin{equation}\label{c4:effect}
 j_U=\left\langle\frac{Q_UY}{a_U},Q_U C_U\right\rangle
     =a_U-\left\langle\frac{Q_UY}{a_U},Q_UY_U^-\right\rangle .
\end{equation}
The second equality holds because the last two terms of the mixed difference vanish upon centering
over the context. We say that the difference is \emph{used} if $j_U>0$.
The strengthened condition has the form $j_U>a_U/2$.
When the intervention is transferred to an earlier boundary with a proved
error $\varepsilon$, we require respectively $j_U>\varepsilon$
or $j_U-a_U/2>\varepsilon$.
\end{definition}

The quantity $j_U$ measures the change along the natural response.
If $a_U=0$, the direction for the normalization in~\eqref{c4:effect}
is undefined.
For example, a large change in an orthogonal direction by itself
does not give a positive $j_U$. In contrast to the removal of a linearly
predictable feature in the activation space
\cite[Thm.~4.2]{p03b-belrose2023}, here the projector acts on the
table over the cases $x$. In the problem of nonlinear erasure with conditional
reconstruction \cite[Thm.~1]{p03b-simai2026} the independence of the
code from the feature is required. Zeroing a single projection does not
guarantee such independence. Methods of consistent substitutions
\cite{p03b-geiger2025,c5-geiger-das} also require an explicit specification of the
intervention. Below its result will be bounded in terms of the derivatives
of the reader itself.

\subsubsection{Independent estimate of the nonlinear part}\label{c4:budget}
For a linear reader the removal completely destroys the chosen
part of the response. A nonlinear reader can restore it from other
differences. In this subsubsection we estimate how large this contribution is, without substituting into the estimate
a previously measured response. We introduce the message domain with bounds on the derivatives (Definition~\ref{c4:domains}) and the remainder estimates (Definition~\ref{c4:bounds}), and Theorems~\ref{c4:t171} and~\ref{c4:t172} give sufficient conditions for the use of a difference.

For smooth segments of the subsequent computation we use the exact transfer of Theorem~\ref{ltint:p00:f09} and the mixed difference of Theorem~\ref{ltint:p00:src:a01:thm:mixed} on the declared domains. These general formulas do not give the required smallness of the nonlinear remainder without additional estimates.

The nonlinear part of the reading is estimated through second derivatives. For this we need a domain that contains all the messages and all the segments between them, and second-order bounds on this domain.

\begin{definition}[Message domain and derivative bounds]\label{c4:domains}
For each port put
\begin{align*}
 z_{i0}&=\mathbb E_\mu Z_i,\\
 S_i^2&=\mathbb E_\mu\|Z_i-z_{i0}\|^2,\\
 \mu_0&=\min_x\mu(x),\\
 R_{i,U}&=(I-P_U)(Z_i-z_{i0}).
\end{align*}
Choose a convex domain $\mathcal D_i$ containing the closed ball
with center $z_{i0}$ and radius $S_i/\sqrt{\mu_0}$.
Denote $z_0=(z_{i0})_i$, $R_U=(R_{i,U})_i$.
On the product of these domains we require, for all the necessary segments, the
remainder estimate
\begin{equation}\label{c4:remainder}
 \|G_c(z_0+r)-G_c(z_0)-DG_c(z_0)r\|
 \le\frac12\sum_{i,k}M_{ik}(c)\|r_i\|\|r_k\|.
\end{equation}
The numbers $M_{ik}(c)$ are nonnegative. Here
\begin{itemize}
\item $z_{i0}$~--- is the mean message of the port $i$, and $z_0$ is the collection of mean messages;
\item $S_i^2$~--- is the mean square deviation of the message of the port $i$ from the mean;
\item $\mu_0$~--- is the smallest mass of an input;
\item $R_{i,U}$~--- is the deviation of the message of the port $i$ after the removal of the component $U$, and $R_U$ is the collection of these deviations;
\item $\mathcal D_i$~--- is the \emph{message domain} of the port $i$;
\item $M_{ik}(c)$~--- are the \emph{derivative bounds}: the coefficients of the first-order remainder estimate for the ports $i,k$.
\end{itemize}
In particular, for a twice continuously
differentiable $G_c$ one can take the upper bounds of the norms of the blocks of the
second derivative with respect to the ports $i,k$.
\end{definition}

From the derivative bounds and the spread of the messages two remainder estimates are formed: one takes into account which part of the messages is preserved after the removal, and the other is common to all subspaces.

\begin{definition}[Remainder estimates]\label{c4:bounds}
Put
\begin{align*}
 T_{ik}(U)&=\bigl(\mathbb E_\mu\|R_{i,U}\|^2\|R_{k,U}\|^2\bigr)^{1/2},\\
 B_U&=\frac12\left\|\sum_{i,k}M_{ik}(c)T_{ik}(U)\right\|_{L^2(\nu)},\\
 B_0&=\frac{1}{2\sqrt{\mu_0}}
  \left\|\sum_{i,k}M_{ik}(c)S_i S_k\right\|_{L^2(\nu)} .
\end{align*}
Here $T_{ik}(U)$ is the mixed moment of the deviations of the ports $i,k$ after the removal, $B_U$ is the remainder estimate that takes the removal into account, and $B_0$ is the uniform estimate. The estimate $B_0$ is the same for all $U$. The quantity $B_U$ takes into account
which part of the messages will be preserved after the removal.
\end{definition}

If the nonlinear remainder is smaller than the margin by which the joint part of the target exceeds the prediction error, then the removal of the difference must decrease the joint part of the response. The following theorem records this quantitatively.

\begin{theorem}[Forced use of a difference]\label{c4:t171}
Under the conditions of Definitions~\ref{c4:joint}--\ref{c4:bounds}
\begin{enumerate}
\item the remainder after the removal and the joint part of the response are bounded as follows:
\[
 \|Q_UY_U^-\|\le B_U\le B_0,\qquad a_U\ge a_{*U}-e;
\]
\item if $e+B_U<a_{*U}$, then
\begin{equation}\label{c4:gap}
 j_U\ge a_{*U}-e-B_U>0,\qquad P_U Z\ne0 ;
\end{equation}
\item if in addition $G_c$ is Lipschitz with a constant $L_U>0$ common over $c$
in the norm of the direct sum of the ports, then
\[
 \|P_U Z\|\ge\frac{a_{*U}-e-B_U}{L_U}.
\]
\end{enumerate}
\end{theorem}
\begin{proof}
\textit{Item~1.} The projector $I-P_U$ contracts the norm, hence
$\mathbb E_\mu\|R_{i,U}\|^2\le S_i^2$.
At every point $\|R_{i,U}(x)\|\le S_i/\sqrt{\mu_0}$.
The same estimate holds for $Z_i-z_{i0}$. Both inputs lie in the
chosen domain, and $T_{ik}(U)\le S_iS_k/\sqrt{\mu_0}$.

We expand $G_c(z_0+R_U)$ by~\eqref{c4:remainder}.
The constant part is annihilated by $P_U$ by virtue of centering.
The coefficients of the linear part do not depend on $x$, and $P_UR_{i,U}=0$.
Hence after the projection only the remainder is left. By the triangle
inequality in $L^2(\mu)$ its norm for the given $c$ does not exceed
$\frac12\sum_{i,k}M_{ik}(c)T_{ik}(U)$. Averaging the squares over $c$,
we obtain the first estimate. The contractivity of $Q_U$ gives
$a_U\ge a_{*U}-e$.

\textit{Item~2.} With a strict margin $a_U>0$. From~\eqref{c4:effect} by the Cauchy--Schwarz
inequality we have $j_U\ge a_U-B_U$. If $P_U Z=0$, two inputs to one
and the same reader would coincide and $j_U$ would be zero.

\textit{Item~3.} We have
\[
 a_{*U}-e\le a_U
 \le\|Q_U(Y-Y_U^-)\|+B_U
 \le L_U\|P_U Z\|+B_U .
\]
For a zero Lipschitz constant this contradicts the strict margin.
\end{proof}

Different computation paths can compensate each other. To take
this into account before taking the norm, one directional second derivative suffices.
The integration of derivatives for estimating interactions is used,
in particular, in the method of integrated Hessians
\cite[Sec.~2]{p03b-janizek2021}. Here the path begins at the mean
state and ends at the state with the component removed.
Second-order terms are also used in estimating the error of the
linear approximation to activation patching
\cite[Prop.~1]{p03b-zhangwang2026patch}. Below the joint part of the
remaining response is estimated.

\begin{theorem}[Directional estimate]\label{c4:t172}
Let in addition $G_c$ be twice continuously differentiable on the necessary
segments, and let $M_{ik}$ bound the corresponding blocks of the Hessian.
For $t$ with density $2(1-t)$ on $[0,1]$, independent of $x,c$,
put
\begin{align*}
 K(t,x,c)&=D^2G_c(z_0+tR_U(x))[R_U(x),R_U(x)],\\
 K^\circ(t,x,c)&=K(t,x,c)-\mathbb E_x K(t,x,c),\\
 B_{\rm dir}(U)&=\tfrac12\bigl(\mathbb E_{t,x,c}\|K^\circ(t,x,c)\|^2\bigr)^{1/2}.
\end{align*}
Here $K$ is the second derivative along the path from the mean state to the state after the removal, $K^\circ$ is its part centered in $x$, and $B_{\rm dir}(U)$ is the \emph{directional estimate} of the remainder. Then
\begin{enumerate}
\item the directional estimate is no worse than the earlier ones:
\[
 \|Q_UY_U^-\|\le B_{\rm dir}(U)\le B_U\le B_0 ;
\]
\item in Theorem~\ref{c4:t171} one can use throughout, in place of $B_U$,
$B_{\rm dir}(U)$.
\end{enumerate}
A separately justified integral
formula for the remainder and the stated bounds on the derivatives along the paths also suffice.
\end{theorem}
\begin{proof}
\textit{Item~1.} The integral remainder $r(x,c)$ equals $\frac12\mathbb E_t K(t,x,c)$.
We include the mean $\mathbb E_x r(x,c)$ in the part of the expansion
that is constant in $x$.
It is still annihilated by $Q_U$, and the remaining part equals
$\frac12\mathbb E_t K^\circ$. By Jensen's inequality the norm of this part
does not exceed $B_{\rm dir}(U)$. For the comparison with $B_U$ we use
the contraction under centering and the estimate
\[
 \|K(t,x,c)\|\le\sum_{i,k} M_{ik}(c)\|R_{i,U}(x)\|\|R_{k,U}(x)\|.
\]
It remains to apply the triangle inequality, as in the preceding
proof. An additional centering over $c$ is also admissible,
since $Q_U$ annihilates functions of $x$ alone.

\textit{Item~2.} In the proof of Theorem~\ref{c4:t171} the quantity $B_U$ is used only as an upper bound for $\|Q_UY_U^-\|$, and item~1 gives such a bound for $B_{\rm dir}(U)$.
\end{proof}

In Appendix~\ref{c4:app-a} we give the computation through the operators of the
transformer, the control of the numerical integration, and the transfer of the
intervention to an earlier boundary.

\subsubsection{From prediction to content}\label{c4:r-content}
The directional effect and the error $e$ are defined through the observation table. In this subsubsection the error $e$ is estimated through the excess of the logarithmic risk, for the case where the observation is the entire probability vector or the logarithms of chosen probabilities, and we derive when the external class is recovered from the observation table (Lemma~\ref{c4:r-content-lemma}). Corollary~\ref{c4:r-two-ops} applies Theorem~\ref{c4:t171} to two successive operations.

\begin{lemma}[From prediction error to content error]\label{c4:r-content-lemma}
Let the observation of the model be the entire probability vector $q$, and let the target
be the true vector $p$. Denote by $\Delta$ the mean excess
of the logarithmic risk over $\mu\otimes\nu$.
\begin{enumerate}
\item By Pinsker's
inequality in the refined form used in the proof of Proposition~\ref{c4:t60},
\[
 e^2=\mathbb E\|p-q\|_2^2\le \Delta .
\]
\item If the estimate is made by a broader
law with risk $R$ and $R\ge\omega\Delta$,
$\omega>0$, then $e\le\sqrt{R/\omega}$.
\item Let the chosen probabilities $p_i$ be at least
$p_0>0$, and let the smallest weight of a pair be $\rho_0>0$. Then
\[
 |q_i-p_i|\le\sqrt{D(p\|q)/2}\le\sqrt{\Delta/(2\rho_0)} .
\]
\item Let, in addition, $m=p_0-\sqrt{\Delta/(2\rho_0)}>0$. Then both $p_i$ and $q_i$
belong to the interval $[m,1]$. If the observation is the logarithms of the chosen probabilities multiplied by
a matrix of fixed contrasts $N$, then on the chosen outcomes it suffices to take
$e\le\|N\|\sqrt{\Delta}/m$.
\item Let $F_*(x,\cdot)$ be given by an external class $S(x)$ and let the minimal
distance between different profiles in $L^2(\nu)$ be $d_S>0$.
For $e<\sqrt{\mu_0}\,d_S/2$ the profile nearest to $Y(x,\cdot)$
belongs to the class $S(x)$ for every $x$.
\end{enumerate}
\end{lemma}
\begin{proof}
\textit{Item~1.} The inequality $\|p-q\|_2^2\le D(p\|q)$ from the proof of Proposition~\ref{c4:t60} is averaged over $\mu\otimes\nu$.

\textit{Item~2.} By item~1, $e^2\le\Delta\le R/\omega$.

\textit{Item~3.} The deviation of one coordinate does not exceed the total variation distance, which by Pinsker's inequality is at most $\sqrt{D(p\|q)/2}$. The weight of a pair is at least $\rho_0$, hence $D(p\|q)\le\Delta/\rho_0$.

\textit{Item~4.} By item~3, $q_i\ge p_i-\sqrt{\Delta/(2\rho_0)}\ge m$.
The logarithm on $[m,1]$ has Lipschitz constant $1/m$, and item~1 gives the estimate of $e$.

\textit{Item~5.} The error of
one row does not exceed $e/\sqrt{\mu_0}$, that is, it is less than half the distance between different profiles.
\end{proof}

For the second result
on a separate pair one should take $\rho_0$ in place of $\mu_0$ and the intrinsic
distance between the responses. The accuracy of the prediction at the first step
is checked separately. The comparison with the profiles is performed by the researcher.

If the original messages each depend on a single role, the joint part can appear only as a result of the first operation. The following corollary shows how Theorem~\ref{c4:t171} verifies both successive operations.

\begin{corollary}[Two successive operations]\label{c4:r-two-ops}
Suppose that the original messages each depend on a single
role and are orthogonal to $H$, and that the condition of
Theorem~\ref{c4:t171} holds for $U=H$. Then
\begin{enumerate}
\item in passing from the original messages to $Z$
a nonzero projection onto $H$ has arisen;
\item neither $Z(x)$ nor
$B(c)$ separately has the joint component $Q_H$, while $Y$ has it;
\item the removal of the previously arisen difference has a
positive effect.
\end{enumerate}
\end{corollary}
\begin{proof}
\textit{Item~1.} By~\eqref{c4:gap} $P_HZ\ne0$, while the projections of the original messages onto $H$ are zero.

\textit{Item~2.} Subtraction of the mean over the context annihilates functions of $x$ alone, and $P_H$ annihilates functions of $c$ alone, since they are constant in $x$ and orthogonal to $H$. By item~1 of Theorem~\ref{c4:t171}, $a_H\ge a_{*H}-e>0$.

\textit{Item~3.} By~\eqref{c4:gap} $j_H>0$.
\end{proof}
This is how two successive operations are verified
in the given computation. This conclusion refers to the declared differences.
It leaves open their localization over ports and the time of their appearance
in the course of training.

\subsubsection{One removal and several directions}\label{c4:r-directions}
Until now a single subspace $U$ was removed. In this subsubsection all of $H$ is removed at once, and the sign of the effect in all directions is determined from one removal. For this the tables are turned into operators from $H$ (Definition~\ref{c4:r-ops} and Lemma~\ref{c4:r-parseval}), and the sign of the effect is expressed through a symmetrized operator (Definition~\ref{c4:r-effect-ops} and Theorem~\ref{c4:t140}).

A table $T(x,c)$ assigns to each contrast $f$ of the first result the mean $\mathbb E_x[f(x)T(x,\cdot)]$~--- a function of the context. In this way the table becomes an operator, and the joint part of the table is expressed through its norm.

\begin{definition}[Operators of tables]\label{c4:r-ops}
Consider outputs in a Euclidean space $E$. For each table $T$
we introduce the operator from $H$ to $V=L^2_0(\nu;E)$
\[
 K_T f=P_{\mathcal C}^0\mathbb E_x[f(x)T(x,\cdot)] .
\]
We also introduce the operator of the complete state
\[
 Jf=\mathbb E_x[f(x)Z(x)].
\]
Here
\begin{itemize}
\item $V$~--- are the functions of the context with values in $E$ and zero mean; the subscript $0$ of the space denotes zero mean;
\item $K_T$~--- is the \emph{operator of the table} $T$;
\item $J$~--- is the \emph{operator of the complete state};
\item $\|\cdot\|_{\rm HS}$~--- is the Hilbert--Schmidt norm; the norm
of an operator without a subscript denotes the operator norm.
\end{itemize}
\end{definition}

\begin{lemma}[Parseval identities]\label{c4:r-parseval}
For every subspace $U\subseteq H$
\begin{equation}\label{c4:parseval}
 \|K_T P_U\|_{\rm HS}=\|Q_U T\|,\qquad
 \|JP_U\|_{\rm HS}=\|P_U Z\|.
\end{equation}
\end{lemma}
\begin{proof}
Let $(f_k)$ be an orthonormal basis of $U$. Then $Q_UT=\sum_kf_k\,K_Tf_k$ and $P_UZ=\sum_kf_k\,Jf_k$. By Parseval's equality the squares of the norms of these sums equal $\sum_k\|K_Tf_k\|^2$ and $\sum_k\|Jf_k\|^2$, that is, the squares of the Hilbert--Schmidt norms of the operators $K_TP_U$ and $JP_U$.
\end{proof}

Under the simultaneous removal of all of $H$ the effect in the direction $f$ is the inner product of the response in this direction and its change. This is a quadratic form in $f$, and its sign is described by a symmetrized operator.

\begin{definition}[Removal operators]\label{c4:r-effect-ops}
Remove all of $H$ at once and put
\begin{align*}
 A&=K_Y,\qquad A^-=K_{Y_H^-},\qquad D=A-A^-,\qquad A_*=K_{F_*},\\
 M&=\tfrac12(A^*D+D^*A),\qquad M_*=\tfrac12(A_*^*D+D^*A_*).
\end{align*}
Put also
\[
 s_*=\inf_{\|f\|=1}\|A_*f\|.
\]
Here
\begin{itemize}
\item $A$ and $A^-$~--- are the operators of the observation table before and after the removal of all of $H$;
\item $D$~--- is the operator of the change under the removal;
\item $A_*$~--- is the operator of the external target;
\item $M$ and $M_*$~--- are the symmetrized effect operators for the response and for the target;
\item $s_*$~--- is the smallest singular value of the operator of the target on $H$.
\end{itemize}
\end{definition}

\begin{theorem}[Sign after a joint removal]\label{c4:t140}
Under the conditions of Definition~\ref{c4:r-effect-ops}
\begin{enumerate}
\item for a unit $f\in H$ with $Af\ne0$ and for all of $H$ with $A\ne0$
we respectively have
\[
 j_{H,f}:=\frac{\langle Af,Df\rangle}{\|Af\|}
 =\frac{\langle f,Mf\rangle}{\|Af\|},\qquad
 j_H=\frac{\operatorname{tr}M}{\|A\|_{\rm HS}} ;
\]
\item a positive effect in at least one direction is equivalent to $\lambda_{\max}(M)>0$;
\item the effect is defined and positive in all nonzero directions if and only if $M>0$;
\item if positivity is required only in those directions where the effect is defined, another criterion is necessary and sufficient:
\[
 M\geq0,\qquad \ker M=\ker A;
\]
\item both extreme eigenvalues, in passing from $M_*$ to $M$,
change by at most $\|A-A_*\|\,\|D\|$;
\item under the conditions of
Theorem~\ref{c4:t171} and $e+B_0<s_*$ the operator $J$ is injective,
$M>0$, and for every $0\ne U\subseteq H$, upon the removal of precisely $U$,
\[
 j_U\ge\sqrt{\dim U}\,s_*-e-B_0>0 .
\]
\end{enumerate}
Here $j_{H,f}$ is the directional effect of the removal of all of $H$ in the direction $f$.
\end{theorem}
\begin{proof}
\textit{Items~1--4.} Symmetrization preserves the quadratic form. If $Af=0$, the value
of the form is zero, and the normalization is undefined. Therefore the existence of a positive value of the form is equivalent to the existence of a positive defined effect. If the form is positive on all nonzero vectors, the kernel of $A$ is zero and the effect is defined everywhere. If positivity is required only outside $\ker A$, the form is nonnegative on the whole space and vanishes exactly on $\ker A$. For a nonnegative self-adjoint form the set of zeros coincides with the kernel of its operator. This gives the criterion of item~4. The sum of the numerators over the basis is
the trace and, by~\eqref{c4:parseval}, the inner product in the numerator
of the group effect.

\textit{Item~5.} The perturbation estimate follows from the fact that
the symmetrization of $(A-A_*)^*D$ does not increase the operator norm.

\textit{Item~6.} By~\eqref{c4:parseval} we have $a_{*U}^2\ge(\dim U)s_*^2$.
We apply Theorem~\ref{c4:t171}. For the line spanned by $f\ne0$,
the equality $Jf=0$ would mean that the removal leaves all messages
in place. This contradicts $j_U>0$. For a single removal of all of $H$
one must also compare $\|Af\|\ge s_*-e$ and
$\|A^-f\|\le\|A^-\|_{\rm HS}\le B_0$ for $\|f\|=1$.
The first quantity is strictly greater than the second, whence
$\langle Af,Df\rangle>0$.
\end{proof}

Under a consistent transfer of the metrics, the reader, and the removal operation
the spectrum is preserved. For an earlier intervention a margin
in the normalized effect exceeding the transfer error is required.

\begin{remark}[Two limiting examples]\label{c4:edges}
Let $u,v,w,k$ be independent equiprobable signs.
For $\chi=uv$, $H=\operatorname{span}\{\chi\}$ we take
\[
 Z=(a\chi,u,v),\qquad G_w(z)=w(z_1+bz_2z_3),\qquad
 a+b=1,\qquad F_*=w\chi .
\]
The error is zero. After the removal there remains $(0,u,v)$.
The directional second derivative $2bw\chi$ is already centered,
so $B_{\rm dir}=|b|$, $j_H=1-b$. For $b\ge0$ the estimate is exact.
For $b=1$ the carrier of the contrast itself disappears, for $b>1$ the effect
is negative.

Now we take $H=\operatorname{span}\{u,v\}$, $Z=u$,
$G_{w,k}(z)=wz$, $F_*=wu+kv/2$. The singular values of the target are
$1$ and $1/2$, we have $B_0=0$, $e=s_*=1/2$. Although $j_H=1$,
$Jv=0$. Thus, in the rank completeness condition strictness is also needed.
\end{remark}

The preceding criteria refer to chosen causal changes. The conditional relevance of a joint object (Definition~\ref{p01:d28}) additionally gives a lower bound on the necessary reading of already formed data. For this the arguments of the reader must be divided into the joint group and all the others.

\begin{definition}[Joint group and the remaining arguments of the reader]\label{c4:r-group}
Consider a finite natural catalog (Definition~\ref{c4:r-realizations}) with normalized weights, the states of all rows of which have one format, that is, the same dimensions and the same arrangement of data (Definition~\ref{p03b:alg-joint}). Let
\begin{itemize}
\item $S$~--- be an independent joint semantic object;
\item $U$~--- be the remaining essential semantic roles and the context;
\item $Y$~--- be the observed outcome, and $p_x=P(Y\mid x)=P(Y\mid S(x),U(x))$ on the complete natural catalog;
\item $A$~--- be the \emph{complete joint group} of previously formed data;
\item $B$~--- be all the remaining live arguments of the actual reader, including the preserved bypass branches;
\item $q_x=G(A_x,B_x)$~--- be the complete response of the actual reader.
\end{itemize}
The coincidence of the law for a given signature is verified independently, and is not derived from the coincidence of a separate semantic attribute. The origin of $A$ is established separately. The semantic label $U$ serves for selecting comparisons and is not added to the physical input. We introduce
\begin{align*}
 K&=I(S;Y\mid U),\\
 K_A&=I(S;Y\mid B,U),\\
 L&=\mathbb E_w D_{\rm KL}(p_x\|q_x).
\end{align*}
Here $K$ is the conditional relevance of $S$ given the known $U$, $K_A$ is the relevance of $S$ that remains after accounting for all other live arguments, and $L$ is the natural excess risk.
\end{definition}

\begin{theorem}[Price of insensitivity to a joint group]\label{c4:alg-G2}
Under the conditions of Definition~\ref{c4:r-group}, for deterministic data $B$ from a natural row, under the stated sufficiency, $Y\perp B\mid S,U$ holds; under random actions this independence is required for the conditional law under consideration. Then
\begin{enumerate}
\item the remaining relevance is bounded from below:
\begin{equation}\label{c4:alg-G1}
 K_A=K-I(B;Y\mid U)\geq(K-I(S;B\mid U))_+;
\end{equation}
\item if $q_x=q_0(B_x,U_x)$ on the natural catalog, then
\begin{equation}\label{c4:alg-G2-eq}
 L=K_A+\mathbb E_{B,U}
 D_{\rm KL}(P(Y\mid B,U)\|q_0(B,U))\geq K_A;
\end{equation}
\item consequently, $L<K_A$ excludes insensitivity to $A$, that is, the equality $q_x=q_0(B_x,U_x)$, on this entire natural catalog.
\end{enumerate}
\end{theorem}
\begin{proof}
\textit{Item~1.} The equality follows from the chain rule for mutual information and conditional independence; the inequality follows from data processing and nonnegativity.

\textit{Item~2.} The equality is a specialization of Theorem~\ref{c4:t90}: we add and subtract the logarithm of the conditional law given $B,U$.

\textit{Item~3.} It follows from item~2.
\end{proof}
$K_A$ characterizes the conditional relevance that remains after accounting for all other live data. A duplicating representation can give $K_A=0$ with a nonzero causal effect of $A$. The semantic label $U$ is used for matching rows, not as an additional argument of the network. For $L<K_A$ the causal reading is certified only after verifying the formation of $A$ and the admissibility of the corresponding replacement. The presence of a predictive dependence does not replace these conditions.

If the reading is sensitive to $A$, then two natural rows with the same remaining arguments must receive different responses when their true laws differ. The following theorem estimates the size and the direction of these differences.

\begin{theorem}[Natural joint contrast]\label{c4:alg-G3}
Under the conditions of Theorem~\ref{c4:alg-G2} put $Z=(B,U)$; here $Z$ denotes this pair and not the complete state. We choose two conditionally independent natural rows $x,x'$ at one $Z$, with $Z$ itself drawn from the natural measure. Denote
\[
 d_p=p_x-p_{x'},\quad d_q=q_x-q_{x'},\quad
 V_p=\mathbb E\|p_x-\mathbb E[p_x\mid Z]\|^2 .
\]
Here $d_p$ and $d_q$ are the differences of the true laws and of the responses of the reader on a pair of rows, and $V_p$ is the spread of the true laws at fixed $Z$. Then
\begin{enumerate}
\item the differences of the responses are bounded from below through the spread of the true laws:
\begin{align}
 \mathbb E\|d_p\|^2&=2V_p,\\
 \mathbb E\|d_q-d_p\|^2&\leq4L,\\
 \sqrt{\mathbb E\|d_q\|^2}
 &\geq(\sqrt{2V_p}-2\sqrt L)_+ ;\label{c4:alg-G3-eq}
\end{align}
\item let $\alpha>0$ be a lower bound for the positive components of $m_Z=P(Y\mid Z)$. For a finite catalog one can take $\alpha=w_{\min}p_{\min}$ with the minimal positive natural weight and true probability. Then $V_p\geq\alpha K_A$ and
\begin{equation}\label{c4:alg-G4}
 \sqrt{\mathbb E\|d_q\|^2}\geq
 (\sqrt{2\alpha(K-I(S;B\mid U))_+}-2\sqrt L)_+ ;
\end{equation}
\item for any $\tau>0$
\begin{equation}\label{c4:alg-G5}
 \Pr\{\|d_p\|\geq\tau,\ \langle d_q,d_p\rangle\leq0\}
 \leq4L/\tau^2.
\end{equation}
\end{enumerate}
\end{theorem}
The proof is given in Appendix~\ref{c4:alg-contrast-proof}.

The comparison of the responses on two rows is connected with an intervention that transfers the group $A$ from one row to the other. Such interventions are used further on, so it is worth naming them.

\begin{definition}[Substitution of a group and mixed input]\label{c4:r-substitution}
The \emph{substitution} of the group $A$ from a natural row $d$, called the \emph{donor}, into a natural row $r$ is the intervention (Definition~\ref{ltint:p00:f11}) that replaces the group $A$ of the row $r$ by the group $A$ of the row $d$ and keeps the other arguments of the row $r$. The resulting input of the reader is called \emph{mixed}. A substitution is called \emph{admissible} if the mixed input belongs to the declared domain of the intervention. A \emph{protocol} is a fixed measure on the admissible mixed inputs.

A \emph{trial} is an input of the reader, natural or mixed, together with a weight; the input of the trial itself is called a \emph{history}. The \emph{natural support} of a history $h$ is an independently verified natural row $h^0$ with the same target law for the same actual reader.
\end{definition}

If the substitution of a previously formed group $A$ between the rows of Theorem~\ref{c4:alg-G3} is admissible, its complete input coincides with the natural input of the donor. For inadmissible pairs the estimate is applied to the unrenormalized admissible mass or is divided by its mass under conditional normalization. Skipped trials are not counted as successful.

\begin{proposition}[Directionality of the natural logit contrast]\label{c4:alg-G5a}
For finite actual logits, $m_Z=\mathbb E[p_x\mid Z]$ and under the conditions of Theorem~\ref{c4:alg-G3}
\begin{enumerate}
\item the natural risk decomposes as follows:
\begin{equation}
 L=K_A+\mathbb E D_{\rm KL}(m_Z\|q_x)
       -\mathbb E\langle p_x-m_Z,\log q_x\rangle;
       \label{c4:alg-G5a-eq}
\end{equation}
\item the mean contrast of the logarithms of the responses is directed along the contrast of the true laws:
\begin{equation}
 \mathbb E\langle p_x-p_{x'},\log q_x-\log q_{x'}\rangle
 \geq2(K_A-L);\label{c4:alg-G5b}
\end{equation}
\item in the last expression the difference of the logarithms of probabilities can be replaced by the difference of the actual centered logits.
\end{enumerate}
\end{proposition}
The proof is likewise given in Appendix~\ref{c4:alg-contrast-proof}. If the mass of inadmissible pairs equals $\delta$, and the norm of the actual difference of logits on them is bounded by $M$, the positivity of the contrast on the remaining unrenormalized admissible mass follows from $2(K_A-L)>\sqrt2 M\delta$. Without a uniform bound the actual integral over the inadmissible mass is used. This direction is determined by the natural logarithmic loss itself. The additional conditions of formation and preservation of the complete $B$ are not lifted.

\subsection{Which differences the network must transmit}\label{c4:spectral}

A language task may have several strong contrasts and many
weak ones. In this subsection we find out which of them must be preserved at each complete live boundary,
and compare two moments of training. Subsubsection~\ref{c4:r-linear} estimates the transmission through the linear part of the reading (Theorem~\ref{c4:sa}), Subsubsection~\ref{c4:r-nonlinear} the transfer of differences by a nonlinear reader (Theorem~\ref{c4:sr}), and Subsubsection~\ref{c4:r-last} the last boundary before the output and the curvature of the risk (Proposition~\ref{c4:late}, Theorem~\ref{c4:hessian}, and Corollary~\ref{c4:volume}). At the end of the subsection Proposition~\ref{c4:alg-H1} singles out the contrasts not explained by the remaining ports of an affine reader. In all comparisons the target,
the measures, the observation, and the metrics are fixed.

\subsubsection{The linear part of the reading}\label{c4:r-linear}
To compare different boundaries, we expand the actual reading
at the mean complete state of each of them. The linear part of such an expansion is a composition of two operators: the first maps a contrast to the change of the complete state, and the second reads this change over the contexts.

\begin{definition}[Linear part of the reading]\label{c4:r-linear-def}
For a complete live boundary $l$ denote
\begin{align*}
 z_l&=\mathbb E Z_l,\\
 J_l f&=\mathbb E[fZ_l],\\
 D_l w&=P_{\mathcal C}^0[DG_{l,c}(z_l)w],\\
 M_l&=D_l J_l .
\end{align*}
Here
\begin{itemize}
\item $z_l$~--- is the mean complete state at the boundary $l$;
\item $J_l$~--- is the operator that maps an input contrast to a vector of the complete state;
\item $D_l$~--- is the \emph{linear part of the reading} over the contexts;
\item $M_l$~--- is their composition;
\item $b_l$~--- is a number that bounds in $L^2(\mu\nu)$
the remainder of the first-order expansion of $G_{l,c}(Z_l)$ at the point $z_l$.
\end{itemize}
\end{definition}

For the estimate of $b_l$ in~\eqref{c4:remainder} one takes $Z_l-z_l$ in full.
After the removal another remainder arises, depending on $U$.

The following theorem shows that the strong directions of the target, that is, the right singular vectors of the operator $A_*$ with large singular values, cannot be suppressed either by the representation $J_l$ or by the reading $D_l$.

\begin{theorem}[Transmission of strong directions]\label{c4:sa}
Denote $\delta_l=e+b_l$, $d_l=\|D_l\|$.
Let $\sigma_i$ be the decreasing singular values of $A_*$,
and $v_i$ and $u_i$ the right and left singular vectors.
Denote by $V_k,W_k$ the spaces of the first $k$ right and left
vectors, $\sigma_k>0$. Then
\begin{enumerate}
\item for any orthogonal projector $P$ in $H$
\begin{align}
 \|A_*-M_l\|_{\rm HS}&\le\delta_l,\label{c4:factor}\\
 \left(\sum_i\sigma_i^2\|Pv_i\|^2\right)^{1/2}
 &\le\delta_l+d_l\|J_lP\|_{\rm HS};\label{c4:weight}
\end{align}
\item if the rank of at least one
factor is at most $h$, we have $\sum_{i>h}\sigma_i^2\le\delta_l^2$;
\item if $P$ selects the eigenvalues of $J_l^*J_l$ at most $\tau^2$,
$\tau\ge0$, then
\[
 \|P P_{V_k}\|\le(\delta_l+d_l\tau)/\sigma_k ;
\]
\item for $\delta_l<\sigma_k$ on all of $V_k$ we have
\[
 d_l\|J_l f\|\ge\|M_l f\|\ge(\sigma_k-\delta_l)\|f\| ;
\]
\item dual estimates hold for $D_l^*$ on $W_k$ with the factor
$\|J_l\|$.
\end{enumerate}
\end{theorem}
\begin{proof}
\textit{Item~1.} The constant term of the expansion vanishes upon multiplication by $f$ and
averaging. The linear one gives $D_lJ_l f$, and the contribution of the remainder is bounded by
$b_l$ by~\eqref{c4:parseval}. Taking into account the prediction error
we obtain~\eqref{c4:factor}. Applying $P$ on the right, we obtain
\eqref{c4:weight}, since on the left stands $\|A_*P\|_{\rm HS}$.

\textit{Item~2.} The tail estimate is the Eckart--Young theorem \cite{c4-ey}.

\textit{Item~3.} For the projector onto small eigenvalues $\|J_lP\|\le\tau$,
hence $\|A_*P\|\le\delta_l+d_l\tau$, and
$\|A_*g\|\ge\sigma_k\|P_{V_k}g\|$. We take $g=Pf$ and pass
to the adjoint product of projectors.

\textit{Item~4.} On $V_k$ itself it suffices to
subtract the error from $\|A_* f\|$.

\textit{Item~5.} For the dual estimates we apply
the same reasoning to $J_l^*D_l^*$.
\end{proof}

We compare this estimate with the perturbation theorem for singular subspaces
\cite{p03b-wedin1972}. Here we fix $V_k$ even for a repeated
$\sigma_k$ and estimate which part of the chosen space
the representation can suppress.

\begin{remark}[Verification of the causal contribution]\label{c4:r-sa-causal}
Denote
$e_U=\|Q_U(Y-F_*)\|$ and let $b_l^-(U)$ bound
$\|Q_UY_U^-\|$. With the Lipschitz constant $L_{l,U}$ from
Theorem~\ref{c4:t171} we obtain
\[
 \|A_*P_U\|_{\rm HS}\le e_U+b_l^-(U)+L_{l,U}\|J_lP_U\|_{\rm HS}.
\]
If $b_l^-(U)\le b$ for all nonzero $U\subseteq V_k$ and
$e+b<\sigma_k$, then $j_U\ge\sqrt{\dim U}\,\sigma_k-e-b>0$.
\end{remark}

\begin{remark}[Relation between layers]\label{c4:r-layers}
By~\eqref{c4:factor} and the triangle inequality
\[
 \|D_l J_l-D_m J_m\|_{\rm HS}\le\delta_l+\delta_m .
\]
The estimate compares the responses of two linear approximations. For the transfer of the complete states themselves
an actual transition $Z_m=T_{ml}(Z_l)$ without new inputs
depending on $x$ or $c$ is required. Let $L_{ml}=DT_{ml}(z_l)$,
and let the remainder be bounded in $L^2$ by the number $b_{ml}$. Then
$\|J_m-L_{ml}J_l\|_{\rm HS}\le b_{ml}$ by the same expansion.
If $q=(\sigma_k-\delta_m)/d_m>b_{ml}$, $d_m>0$, then for
$f\in V_k$, $w=J_l f$,
\[
 \|L_{ml}w\|\ge(q-b_{ml})\|f\|
 \ge(q-b_{ml})\|w\|/\|J_l\| .
\]
The positivity of the first margin for $f\ne0$ excludes $J_l=0$.
\end{remark}

\begin{remark}[What changed during training]\label{c4:r-training}
We omit the index of the boundary. Comparing the states at the moments $0$ and $t$,
put $D_0'=(\|A_*-M_0\|_{\rm HS}-\delta_t)_+$, where
$z_+=\max\{z,0\}$. By the triangle inequality
$\|M_t-M_0\|_{\rm HS}\ge D_0'$. From~\eqref{c4:weight} for $d_t>0$
it follows that
\[
 \|(J_t-J_0)P_{V_k}\|_{\rm HS}\ge
 \left(\frac{(\sqrt{\sum_{i\le k}\sigma_i^2}-\delta_t)_+}{d_t}
       -\|J_0P_{V_k}\|_{\rm HS}\right)_+ .
\]
The change of $D^*$ on $W_k$ is estimated analogously with the divisor
$\|J_t\|>0$. If the initial rank of $J_0$ is less than $k$, and
$\delta_t<\sigma_k$, then the rank has grown. With a sufficient initial
representation, it could have been the reader alone that changed.

On the Euclidean gradient flow of the risk $R$, for a smooth map
$\theta\mapsto M$ we have
\[
 (D_0')^2\le(R_0-R_t)\int_0^t\|D_\theta M(\theta_s)\|^2\,ds .
\]
The norm of $D_\theta M$ is computed as an operator norm from the Euclidean
parameter space to the space with the Hilbert--Schmidt norm.
Indeed, we integrate the derivative along the flow and apply the
Cauchy--Schwarz inequality with $\dot R=-\|\nabla R\|^2$. For gradient steps
$\eta_n\le1/L_R$ with an $L_R$-Lipschitz gradient on their segments
the right-hand side is replaced by
$2(R_0-R_t)\sum_{n<t}\eta_n L_{M,n}^2$. Here $L_{M,n}$ bounds
the derivative at the step, and the decrease of the risk at the step is at least
$\eta_n\|\nabla R_n\|^2/2$ by Taylor's formula.
\end{remark}

\subsubsection{Transfer of differences by a nonlinear reader}\label{c4:r-nonlinear}
Different groups of states may have the same mean.
Then the first moment $J_l f$ for the corresponding contrast is zero,
although the groups themselves are distinguishable. Therefore, instead of the first moment we transfer the signed measure itself that the contrast defines on the complete states. Its size is measured by the cost of transport.

\begin{definition}[Kantorovich--Rubinstein norm]\label{c4:r-kr}
For a measure of zero
mass on a finite metric space denote by
$\|\cdot\|_{\rm KR}$ the minimal cost of transporting the positive
part to the negative one with a price equal to the distance. This quantity is called the \emph{Kantorovich--Rubinstein norm}.
\end{definition}

\begin{example}
For two points $z\ne z'$ the measure $\delta_z-\delta_{z'}$ has norm $d(z,z')$: a unit of mass must be transported from $z$ to $z'$.
\end{example}

\begin{theorem}[Transfer over natural states]\label{c4:sr}
Let on the complete live boundary $l$ with a metric $d$ on the complete states be given
\[
 \Lambda_l f=\sum_x\mu(x)f(x)\delta_{Z_l(x)},\qquad
 g_l(z)=P_{\mathcal C}^0[G_{l,c}(z)] .
\]
Denote by $L_l$ the Lipschitz constant of $g_l$ on the set of
actual states. Here $\Lambda_l f$ is the signed measure that the contrast $f$ defines on the complete states, and $g_l$ is the reading centered over the context. Then
\begin{enumerate}
\item the reading of a contrast is the integral over this measure, and
\[
 Af=\int g_l\,d(\Lambda_l f),\qquad
 \|A_*f\|\le e\|f\|+L_l\|\Lambda_l f\|_{\rm KR};
\]
\item if $\sigma_k>e$, then $L_l>0$ and
\[
 \|\Lambda_l f\|_{\rm KR}\ge
 \frac{\sigma_k-e}{L_l}\|f\|,\qquad f\in V_k ;
\]
\item in particular, at each such boundary there are at least $k+1$ distinct
states;
\item for an orthonormal basis $(f_j)$ of the space $U$
\[
 \|A_*P_U\|_{\rm HS}\le e_U+
 L_l\left(\sum_j\|\Lambda_l f_j\|_{\rm KR}^2\right)^{1/2}.
\]
\end{enumerate}
\end{theorem}
\begin{proof}
\textit{Item~1.} Coinciding states enter the sum with the common mass. The sum equals
$Af$ by definition. For any transport plan $\pi$ between the positive
and negative parts of the measure the integral equals
$\sum_{z,z'}\pi(z,z')(g_l(z)-g_l(z'))$. We bound its norm by the cost of the
plan multiplied by $L_l$, and take the minimum. Adding the error
$A_*-A$, we obtain the estimates.

\textit{Item~2.} On $V_k$ we have $\|A_*f\|\ge\sigma_k\|f\|$, and item~1 gives $(\sigma_k-e)\|f\|\le L_l\|\Lambda_lf\|_{\rm KR}$.

\textit{Item~3.} The space of measures of zero mass on
$n$ points has dimension $n-1$, and $\Lambda_l$ is injective on
$V_k$.

\textit{Item~4.} We add the squares of the estimates for $Af_j$ and add
$\|(A_*-A)P_U\|_{\rm HS}$.
\end{proof}

\begin{remark}[Transfer through subsequent steps and over the course of training]\label{c4:r-sr-transfer}
For $Z_m=T_{ml}(Z_l)$ without new arguments
$\Lambda_m f=(T_{ml})_\#\Lambda_l f$, where the sign $\#$ denotes the image of a measure.
We choose a state $z_0$ at the first boundary and put
$R_l^2=\mathbb E d(Z_l,z_0)^2$. Transport through $z_0$ and the
Cauchy--Schwarz inequality give $\|\Lambda_l f\|_{\rm KR}\le R_l\|f\|$. For $\sigma_k>e$
we obtain for $f\in V_k$
\[
 \frac{\sigma_k-e}{L_m R_l}\|\Lambda_l f\|_{\rm KR}
 \le\|\Lambda_m f\|_{\rm KR}
 \le\operatorname{Lip}(T_{ml})\|\Lambda_l f\|_{\rm KR}.
\]
On the right we transferred the optimal plan. Analogously in one metric,
transporting the mass $\mu(x)|f(x)|$ between the states at the moments $0,t$,
for a unit $f\in V_k$ with $e_t<\sigma_k$ we have
\[
 \big(\mathbb E d(Z_{l,t},Z_{l,0})^2\big)^{1/2}
 \ge\left((\sigma_k-e_t)/L_{l,t}-\|\Lambda_{l,0}f\|_{\rm KR}\right)_+ .
\]
Such a transfer is possible already when the entire prefix is stored. For a conclusion
about the acquisition of a difference a positive initial deficit is needed.
\end{remark}

\subsubsection{The last boundary and the curvature of the risk}\label{c4:r-last}
After the complete prefix $\xi=(x,c)$ there is a particularly simple complete live boundary (Definition~\ref{ltint:p00:boundary})~--- the last boundary before the output; the complete state at it is read affinely. In this subsubsection we introduce the target and the actual operators of the last boundary (Definition~\ref{c4:r-last-def}). Proposition~\ref{c4:late} describes the affine reading, Theorem~\ref{c4:hessian} estimates the curvature of the risk, and Corollary~\ref{c4:volume} estimates the contraction of the volume of the ensemble of parameters.

\begin{definition}[Operators of the last boundary]\label{c4:r-last-def}
We include the last normalization in $z(\xi)$, so that the logits equal $Wz+b$.
We choose the subspace $E$ of zero-sum contrasts on the tokens
$S$ with positive target probabilities. On the remaining tokens
we extend the contrasts by zero. Put $Y=P_E\log q$,
$F_*=P_E\log p$, where the logarithms are taken on $S$. For a given in advance
$U_0\subseteq L^2_0(\mu\nu)$ we define
\[
 T_*f=\mathbb E[f F_*],\quad T f=\mathbb E[fY],\quad
 J f=\mathbb E[f z],\quad W_E=P_E W,\quad w=\|W_E\|.
\]
Here
\begin{itemize}
\item $z(\xi)$~--- is the last complete state after the prefix $\xi$, and $W,b$ are the matrix and the bias of the output;
\item $Y$ and $F_*$~--- are the actual and the target logarithms of probabilities, projected onto $E$;
\item $T_*$ and $T$~--- are the target and the actual operators on $U_0$;
\item $J$~--- is the operator of the last complete state;
\item $W_E$~--- is the output matrix projected onto $E$, and $w$ is its norm.
\end{itemize}
\end{definition}

For $U_0=H\otimes L^2_0(\nu)$ the Hilbert--Schmidt norms of $T_*$
and $A_*$ for one observation are equal. A regrouping of the indices of the tensor
may change the rank.

\begin{proposition}[Affine reading]\label{c4:late}
Under the conditions of Definition~\ref{c4:r-last-def}
\begin{enumerate}
\item $T=W_EJ$ and $\|T-T_*\|_{\rm HS}\le e=\|Y-F_*\|$;
\item if at least one factor has rank at most $h$, then
$e^2\ge\sum_{i>h}s_i^2$, where $s_i$ are the singular values of $T_*$;
\item for $w>0$
\[
 \sigma_i(J)\ge(s_i-e)_+/w,\qquad
 \|J\|_{\rm HS}\ge(\|T_*\|_{\rm HS}-e)_+/w ;
\]
\item denote by $P_U$ the orthogonal projection over the complete prefix
$\xi$ onto $U\subseteq U_0$; replacing $z$ by $z-P_Uz$ we obtain
$P_UY^-=0$;
\item if $\|T_*P_U\|_{\rm HS}>\|P_U(Y-F_*)\|$, the directional effect
equals $\|P_UY\|>0$.
\end{enumerate}
\end{proposition}
\begin{proof}
\textit{Item~1.} The projection annihilates the common shift of the logits, and the centeredness of $f$
annihilates the bias $b$. We obtain an exact factorization.

\textit{Items~2 and~3.} We apply
\eqref{c4:parseval} in the variable $\xi$ and the variational principle
$s_i\le\sigma_i(T)+e\le w\sigma_i(J)+e$. The remaining estimates
follow as in Theorem~\ref{c4:sa}.

\textit{Items~4 and~5.} Under the removal the projector commutes
with the common matrix and annihilates the constant bias. Therefore by~\eqref{c4:effect} the directional effect equals $\|P_UY\|$, and by~\eqref{c4:parseval} and the triangle inequality it is at least $\|T_*P_U\|_{\rm HS}-\|P_U(Y-F_*)\|$.
\end{proof}

This is a variant of the rank restriction of the softmax output
\cite[Prop.~1]{c4-yang}. Even with shared weights of the reading and the input
the equality for a single last boundary is preserved. From this one cannot tell which part of the early message
is reused. It is precisely this difference between the reading of a code
and its subsequent use that Wang and coauthors test in experiments
with repeated application of a block \cite[Appendix~E.3]{c5-wang}.

If the output matrix is trained freely, the strong contrasts of the target force the risk to be convex in many directions. The following theorem gives the number of such directions and a lower bound for the curvature.

\begin{theorem}[Curvature with a free output]\label{c4:hessian}
Let the matrix $W$ vary independently, let all parameters be trained
jointly in Euclidean coordinates, and let $R$ be a twice continuously
differentiable mean logarithmic risk. The training measure
dominates the diagnostic one with the factor $\omega>0$. Let
$m=\dim E>0$, $a_\theta=\min_{\xi,i\in S}q_i(\xi)>0$.
\begin{enumerate}
\item If $s_k>e$, the Hessian of the entire risk has at least $km$ eigenvalues
not less than
\[
 \omega a_\theta ((s_k-e)/w)^2 .
\]
\item At an attained interior local minimum $\theta_*$, for
$\|T_*\|_{\rm HS}>e_*$ we have
\[
 \operatorname{tr}\nabla^2 R(\theta_*)\ge
 \gamma_*:=\omega a_{\theta_*}m
 \frac{(\|T_*\|_{\rm HS}-e_*)^2}{w_*^2}>0 .
\]
\end{enumerate}
Here $e_*$ and $w_*$ are the values of $e$ and $w$ at the point $\theta_*$.
\end{theorem}
\begin{proof}
\textit{Item~1.} Along the line $W+tB$ with the image of $B$ in $E$ the second derivative of the loss
equals the variance of the components of $Bz$ with respect to $q$. For $v\in E$
\[
 \operatorname{Var}_q(v)=\min_\lambda\sum_i q_i(v_i-\lambda)^2
 \ge a_\theta\min_\lambda\sum_{i\in S}(v_i-\lambda)^2
 =a_\theta\|v\|^2.
\]
The other prefixes give a nonnegative contribution. By Bessel's inequality
$\mathbb E zz^*\ge JJ^*$, whence the second derivative of the risk is at least
$\omega a_\theta\|BJ\|_{\rm HS}^2$. We restrict $B$ to the first $k$
left directions of $J$, setting it equal to zero on the complement.
We apply Proposition~\ref{c4:late} and the min-max principle on the resulting
$km$-dimensional space.

\textit{Item~2.} At a minimum the Hessian is positive
semidefinite. Summation over all matrix units with values
in $E$ gives the factor $m\|J\|_{\rm HS}^2$, and on the complement the diagonal
entries are nonnegative.
\end{proof}

We relate the trace of the Hessian to the change of the distribution of the parameters.
For one step we use the formula for the change of entropy through the
Jacobian of the transformation \cite[Eq.~(2)]{c4-duvenaud}.
Its continuous analog for a flow is given
in~\cite[Thm.~1]{c4-chen}. The preceding theorem gives here the sign
and a numerical bound in terms of the contrasts of the language task.

\begin{corollary}[Volume of the ensemble]\label{c4:volume}
Let the initial parameters have a density with compact support
and finite differential entropy $h$. Consider a neighborhood of the minimum of Theorem~\ref{c4:hessian}.
\begin{enumerate}
\item In some neighborhood
of such a minimum, as long as the whole ensemble remains in it, for
$\dot\theta=-\nabla R$ we have
\[
 h(\Theta_t)-h(\Theta_0)=-\int_0^t\mathbb E\operatorname{tr}
 \nabla^2R(\Theta_s)\,ds\le-\gamma_*t/2 .
\]
\item For a step $\eta>0$ from a convex ball in this neighborhood, for
$\eta\sup\|\nabla^2R\|<1$ the change of entropy is at most $-\eta\gamma_*/2$.
\end{enumerate}
\end{corollary}
\begin{proof}
\textit{Item~1.} By continuity one can ensure a trace of at least $\gamma_*/2$.
The differential of the flow satisfies $\dot L=-\nabla^2R\,L$, $L_0=I$.
Jacobi's formula for $\log\det L$ and the change of variables give the equality.

\textit{Item~2.} For a step the map is injective, since distances contract
no more strongly than by the factor $1-\eta\sup\|\nabla^2R\|>0$.
The logarithm of the determinant of its Jacobian equals the sum of $\log(1-\eta\lambda_i)$
over the eigenvalues of the Hessian. Each summand is at most
$-\eta\lambda_i$. Repeating the estimate requires control of the support.
\end{proof}

The spectral estimates characterize the differences that the reader can transmit. For an actual affine reader the natural table also allows one to single out all contrasts not explained by the remaining ports, even when no concrete natural remainders coincide for any pair of rows.

\begin{proposition}[Natural cancellation of the remaining arguments]\label{c4:alg-H1}
Let the actual complete reader have the form $\ell(a,b)=W_Aa+W_Bb+b_0$. The groups $A$ and $B$ form a jointly admissible partition of its input ports, and not an independent partition of the network. Denote by
\[
 H_A=(\sqrt{w_x}a_x)_x,\quad H_B=(\sqrt{w_x}b_x)_x,\quad
 L=W_AH_A+W_BH_B
\]
the natural tables with the same positive weights $w_x$, including a unit coordinate in $B$ for the bias (the corresponding column of the matrix $W_B$ includes $b_0$). Here the actual logits and the reading matrices are centered over the output coordinates. Let $L^*=(\sqrt{w_x}\ell_x^*)_x$ be the weighted table of independently defined centered logits of the positive target laws, and let $\mu>0$ be a lower bound of the Hessian of logsumexp on the centered subspace along the corresponding segments from the targets to the actual logits. Put
\[
 P_B=I-H_B^+H_B,\qquad J=H_AP_B.
\]
Here $P_B$ is the projector that annihilates everything explained by the arguments $B$, and $J$ is the part of the table $A$ that $B$ does not explain. Then
\begin{enumerate}
\item the response on the unexplained part equals
\begin{equation}
 W_AJ=LP_B;\label{c4:alg-H1-eq}
\end{equation}
\item its deviation from the target is bounded by the natural excess risk:
\begin{equation}
 \|W_AJ-L^*P_B\|_F\leq\sqrt{2L_N/\mu};
 \label{c4:alg-H2}
\end{equation}
\item if $\|L^*P_B\|_F>\sqrt{2L_N/\mu}$, then $W_AJ$ cannot be zero.
\end{enumerate}
\end{proposition}
\begin{proof}
\textit{Item~1.} We multiply the table $L$ on the right by the orthogonal projector $P_B$; we have $H_BP_B=0$.

\textit{Items~2 and~3.} We apply the contractivity of the projector and the quadratic lower bound of the logarithmic risk.
\end{proof}
This criterion concerns the accessible class of precisely affine readings, and not all functions of $B$. It can be nonzero even for $K_A=0$.

If the remaining arguments each depend on a single original role, then the joint contrasts pass through the projector $P_B$ without loss. The following lemma records this equality.

\begin{lemma}[Cancellation of the contribution of separate roles]\label{c4:r-H3}
Let each block of $B$ be a function of one of the original roles of the joint construction of Chapter~\ref{sec:p01}. Then for a centered class function $k(S)$ with zero conditional mean over each of these roles
\begin{equation}\label{c4:alg-H3}
 H_Bc=0,\qquad c_x=\sqrt{w_x}k(S(x)).
\end{equation}
\end{lemma}
\begin{proof}
Each block of the product is $\mathbb E_w[b(x)k(S(x))]$ and equals zero by the conditional expectation; the same holds for the unit coordinate.
\end{proof}
This condition does not presuppose the absence of information about the joint meaning in the complete $B$. If $B$ already contains another joint reader, its contribution must be taken into account, and~\eqref{c4:alg-H3} may fail. If the means of all $B$-blocks over two classes are equal, the difference of their means gives an admissible natural contrast with a canceled contribution of $B$.

\subsection{Consistency of representation and reading}\label{c4:geometry}

From one and the same prediction two descriptions of the distances
between contrasts can be obtained. The first is built from the complete states of the network, the second
from the target logits and the output matrix. In this subsection we determine how exactly they
must coincide. Two metrics on contrasts are introduced (Definitions~\ref{c4:r-norm} and~\ref{c4:r-metrics}). Theorem~\ref{c4:gc-r-a} counts the number of constraints that their equality imposes, Theorem~\ref{c4:gc-r-b} connects the closeness of the metrics with information, and Theorem~\ref{c4:gc-r-c} connects it with the course of the gradient flow. Then Theorems~\ref{c4:alg-E11} and~\ref{c4:alg-F9} and Propositions~\ref{c4:alg-H6}, \ref{c4:alg-H7}, and~\ref{c4:alg-H9} transfer the natural estimate to mixed inputs (Definition~\ref{c4:r-substitution}).

The last complete state is obtained by normalization and is read by the output matrix. The following definition fixes this part of the computation in the form in which its parameters are divided into two blocks: before the normalization and after it.

\begin{definition}[Normalization and reading of the output]\label{c4:r-norm}
We use the base normalization
\[
 N(x)=x/\sqrt{\varepsilon+\|x\|^2/d},\qquad \varepsilon>0 .
\]
The parameters $a$ determine the input $x_a$ of the normalization and thereby $z_a=N(x_a)$.
The block $b$ includes the scales of the normalization and the free output matrix.
Denote by $W$ their product after projection onto the contrasts
of the vocabulary, and require full column rank $d$. Here
\begin{itemize}
\item $d$~--- is the dimension of the normalized vector;
\item $a$~--- are the parameters on which the input $x_a$ of the normalization depends;
\item $z_a$~--- is the last complete state;
\item $b$~--- is the block of parameters of the reading, and $W$ is the reading matrix after projection onto the contrasts of the vocabulary.
\end{itemize}
\end{definition}

By default we take
the whole centered logit vector and strictly positive $p$.
For a smaller projection injectivity is needed after the same projection
in which the target is given.

The metric of the representation measures the distances between contrasts by the complete states, and the metric of the reading measures them by the target logits recomputed through the output matrix. For an exact prediction they coincide.

\begin{definition}[Metrics of the representation and of the reading]\label{c4:r-metrics}
On a fixed space of centered functions of the prefix
$U_1$ of dimension $r>0$ let $T f=\mathbb E[f P_E\log p]$
be injective. Here $T$ denotes the target operator constructed by the same
formula as $T_*$ in Definition~\ref{c4:r-last-def}, on the space $U_1$. Put
\[
 J(a)f=\mathbb E[f z_a],\qquad
 G_A=J^*J,\quad G_B=T^*(WW^*)^+T,\quad s=r(r+1)/2 .
\]
Here
\begin{itemize}
\item $J(a)$~--- is the operator of the complete state at the parameters $a$;
\item $G_A$~--- is the \emph{metric of the representation};
\item $G_B$~--- is the \emph{metric of the reading};
\item the superscript $+$ denotes the Moore--Penrose pseudoinverse;
\item $s$~--- is the dimension of the space of symmetric matrices of order $r$.
\end{itemize}
Symmetric matrices of order $r$ form a Euclidean space
of dimension $s$ with the Frobenius norm.
\end{definition}

Under the alignments of Chapter~\ref{p03b:chapter}
that preserve the marked normalization on the whole space and the standard
reading, an orthogonal change of coordinates $z\mapsto Oz$ replaces
$W$ by $WO^*$ and leaves both matrices unchanged. The equality of
predictions on a finite sample by itself does not give such an alignment.
For comparison, in the theorem on the identifiability of decoders
\cite[Thm.~4.1]{p03-konda2026} functions are compared on all
admissible real input matrices under additional
conditions on the parameters.

\begin{theorem}[Number of constraints]\label{c4:gc-r-a}
\begin{enumerate}
\item For an exact prediction $T=WJ$, $G_A=G_B>0$.
\item Near each such point,
for smoothness of class $C^j$, $j\ge1$, the equality of metrics defines
a $C^j$-submanifold of codimension $s$ containing all exact solutions.
\item Suppose that the local spaces of functional classes
$N_A,N_B$ are smooth, the quotient projections are submersions,
and the set of exact pairs has a smooth branch $\mathcal M$ with projections
onto embedded submanifolds $P_A,P_B$ that are also
submersions. If the rank of the common metric on the branch equals $k$, then
\[
 \operatorname{codim}_{P_A\times P_B}\mathcal M\ge k,\qquad
 \operatorname{codim}_{N_B}P_B\ge s-k .
\]
\end{enumerate}
\end{theorem}
\begin{proof}
\textit{Items~1 and~2.} From $W^+W=I$ it follows that $J=W^+T=:T_B$ in an exact solution.
The injectivity of $T_B$ is preserved in a neighborhood.
For fixed nonzero scales one can replace $W$ by $WC^{-1}$
for any matrix $C$ near the identity. Then $T_B$ is replaced by
$CT_B$. The differential of the metric $G_B$ in such a family acts by the
rule $K\mapsto T_B^*(K^*+K)T_B$. For a symmetric matrix $S$
take $K=(T_B^+)^*S T_B^+/2$. Hence the difference of the metrics is a
submersion, and the regular level set theorem applies.

\textit{Item~3.} After factorization the surjectivity of the differential of $G_B$ is preserved.
On $P_A,P_B$ the images of the differentials coincide with the image of the common
metric on the branch by virtue of the condition on the projections. Therefore on the product
of constraints the difference has rank $k$, and its kernel contains
the tangent space of $\mathcal M$. The restriction to $P_B$
lowered the rank from $s$ to $k$, which requires the loss of at least $s-k$
dimensions.
\end{proof}

The branch of exact solutions may be smaller than the count of the codimension allows: fixing each block separately is possible.

\begin{example}
For independent signs $u,v$ take $h=4+u+2v$, $g(h)=h/\sqrt{1+h^2}$,
a single output contrast $w g(ah)$ with $a,w>0$ and the target $g(h)$.
On the line $uv$ the target is nonzero by the strict concavity of $g$ for $h>0$.
For different $h_i,h_j$ the ratio $g(ah_i)/g(ah_j)$ is strictly monotone
in $a$, so an exact solution fixes $a=1$, and then $w=1$.
In this scalar profile $s=1$, but the branch is the entire product
of two one-point projections.
\end{example}

If the risk is small, the metrics are close, and the observation of one metric carries much information about the other. The following theorem measures this information by the relative entropy of the joint law.

\begin{theorem}[Information about the metric]\label{c4:gc-r-b}
Let the parameters of the ensemble at each moment belong to one compact set
in the domain of injectivity of $W$. Let $R=\mathbb E D(p\|q)$ be the
excess risk on a law covering the diagnostic with weight $\omega>0$.
Let $X_t=G_A(a_t)$, $Y_t=G_B(b_t)$,
and let $\nu$ be a fixed probability on symmetric matrices
with a smooth positive bounded density.
\begin{enumerate}
\item There exists a finite $K_0$ such that
$\|G_A-G_B\|_F^2\le K_0R$.
\item There exists a constant $C$ that does not depend on time and for which
\begin{align*}
 C_t&=D(P_{X_tY_t}\|P_{X_t}\otimes\nu)\\
    &=I(X_t;Y_t)+D(P_{Y_t}\|\nu)
 \ge \tfrac{s}{2}\log(1/\mathbb E R_t)-C .
\end{align*}
\item For zero mean risk
$C_t=+\infty$.
\item For finite differential entropies also
\[
 I(X_t;Y_t)+h(Y_0)-h(Y_t)
 \ge \tfrac{s}{2}\log(1/\mathbb E R_t)-C' .
\]
\end{enumerate}
Here $X_t$ and $Y_t$ are the metrics of the representation and of the reading at the moment $t$, and $C_t$ is the \emph{information about the metric}.
\end{theorem}
\begin{proof}
\textit{Item~1.} On the compact set denote by $m_0>0$ the minimum of the observed probabilities
$p,q$, and by $L,M$ the maxima of $\|W^+\|$ and $\|WJ\|_F+\|T\|_F$.
The estimate of logarithms and Bessel's inequality give
$\|WJ-T\|_F^2\le R/(\omega m_0^2)$. Subtracting the Gram matrices for
$W^+WJ$ and $W^+T$, we obtain the required bound with
$K_0=L^4 M^2/(\omega m_0^2)$.

\textit{Items~2--4.} We apply the chain rule for relative entropy and the Gaussian
bound used in rate--distortion theory
\cite[Ch.~10]{p01-cover2006}, \cite[Thm.~1]{c4-riegler}. For finite $C_t$ we compare the joint
measure with $P_{X_t}(dx)\varphi_\sigma(y-x)\,dy$, where $\varphi_\sigma$
is the density with covariance $\sigma^2 I$ and zero mean.
From the nonnegativity of the relative entropy with respect to this measure it follows that
\[
 C_t\ge-\tfrac s2\log(2\pi\sigma^2)
        -K_0\mathbb E R_t/(2\sigma^2)-\log M_0 ,
\]
where $M_0$ bounds the density of $\nu$. The logarithm of the ratio of two
reference densities is bounded on the compact set for each $\sigma>0$.
We choose $\sigma^2=K_0\mathbb E R_t/s$ for positive mean risk.
For zero risk the joint measure is concentrated on the diagonal, which has
zero measure for $P_{X_t}\otimes\nu$. The last estimate of the theorem
follows from the boundedness of the logarithm of the density of $\nu$ on the support.
\end{proof}

\begin{remark}
The quantity $C_t$ can grow because of the concentration of a single metric.
If $C_0<\infty$ and $\mathbb E R_t\to0$, then by
Theorem~\ref{c4:gc-r-b} the quantity $C_t-C_0$ grows without bound.
For this it is important to control the initial distribution.
For example, independent initial blocks with bounded
densities on a small compact set from Theorem~\ref{c4:gc-r-a} suffice.
In local coordinates of the submersion the density of $Y_0$ is obtained by
integrating a bounded density over bounded sections.
The compact set is covered by a finite number of such charts.
\end{remark}

Near an exact solution the rate of decrease of the risk along the gradient flow is given by the \L{}ojasiewicz inequality. This gives the rate at which the information about the metric grows.

\begin{theorem}[Local acquisition of information]\label{c4:gc-r-c}
Let the complete risk $R$ be analytic in a neighborhood of a finite interior
exact solution $\theta_*$ in the indicated domain.
\begin{enumerate}
\item For the Euclidean
gradient flow of all parameters there exists a common initial
neighborhood from which the trajectories converge to exact solutions.
\item For an ensemble with compact support in it and $C_0<\infty$ there exist
$c>0$, $\eta\in[1/2,1)$ and a constant $C$ such that
\[
 C_t\ge
 \begin{cases}
 sc^2t/2-C,&\eta=1/2,\\
 s\log(1+t)/(2(2\eta-1))-C,&\eta>1/2.
 \end{cases}
\]
\end{enumerate}
\end{theorem}
\begin{proof}
\textit{Item~1.} We use the \L{}ojasiewicz gradient inequality
$\|\nabla R\|\ge c R^\eta$ near a zero minimum
\cite{c4-absil}. Before leaving a small closed ball the length of the path
does not exceed $R_0^{1-\eta}/(c(1-\eta))$. This follows
by differentiating $R^{1-\eta}$ for $R>0$. Upon reaching zero
the motion stops. We shrink the initial ball so that the length
does not suffice to reach the boundary. Now the flow continues for all $t\ge0$
and has a limit.

\textit{Item~2.} Integrating $\dot R\le-c^2 R^{2\eta}$ gives
$R_t\le R_0\exp(-c^2t)$ for $\eta=1/2$, and for $p=2\eta-1>0$
and $R_0>0$ gives $R_t\le(R_0^{-p}+pc^2t)^{-1/p}$.
We substitute the common upper bound for $R_0$ and apply
Theorem~\ref{c4:gc-r-b}.
\end{proof}

The estimates refer to a continuous flow in a neighborhood of an attainable
target. They leave open the entry into this neighborhood from afar
and the monotonicity of $C_t$.

The geometry of consistency of representation and reading considered here does not require the coincidence of all physical realizations of one law. To transfer a natural estimate to a mixed input one must establish which of its differences the reader actually reads. The following theorem shows that what is essential is the coverage of the complete difference between the mixed and the natural input by natural intraclass differences.

\begin{theorem}[Natural contrast coverage]\label{c4:alg-E11}
Let $\ell_x=Wa_x+b$ be the complete centered affine reading after all preceding computations, and let $m_s$ be the natural conditional mean of $a_x$ for a sufficient semantic label $s$. We introduce the natural table of intraclass differences and the table of mixed contrasts:
\[
 X=(\sqrt{w_x}(a_x-m_{s(x)}))_x,\qquad
 D=(\sqrt{\mu_h}(a_h-a_{h^0}))_h.
\]
Here $h^0$ is the natural support of the history $h$ (Definition~\ref{c4:r-substitution}) with the same target law for one actual reader, and $\mu_h$ are fixed weights of the trials. Denote $C=X^+D$, $U_D=(I-XX^+)D$, $V_\ell=\|WX\|_F^2$, and by $B_{\rm act}$ the weighted sum of squares of the differences of the probabilistic responses of $h,h^0$. Here $U_D$ is the part of the mixed contrasts not covered by the natural ones, and $V_\ell$ is the natural intraclass spread of the reading. Then
\begin{enumerate}
\item the differences of the responses are bounded as follows:
\begin{equation}\label{c4:alg-E11-eq}
 \sqrt{B_{\rm act}}\leq \|C\|_{\rm op}\sqrt{V_\ell}
                          +\|WU_D\|_F;
\end{equation}
\item if $\operatorname{im}D\subseteq\operatorname{im}X$, the remainder $U_D$ is zero;
\item under this coverage condition, if in addition logsumexp has a lower bound $\mu>0$ of the Hessian on the centered subspace along the segments from the means to the natural centered logits, then
\begin{equation}\label{c4:alg-E12}
 B_{\rm act}\leq\|X^+D\|_{\rm op}^2 V_\ell
 \leq \frac{2\|X^+D\|_{\rm op}^2}{\mu}L_N;
\end{equation}
\item for a nontrivial space of centered outputs the condition
\[
 WX=0\ \Longrightarrow\ WD=0
 \quad\text{for all linear }W
\]
is equivalent to $\operatorname{im}D\subseteq\operatorname{im}X$; for one fixed $W$, $WU_D=0$ suffices.
\end{enumerate}
\end{theorem}
The proof is given in Appendix~\ref{c4:alg-cover-proof}. A mixed state may coincide with no natural state. What is essential is the coverage of its complete difference, and not the coincidence of coordinates. Only the action $WU_D$ of the part not covered by natural contrasts requires a separate estimate. Nonlinear preceding segments are already included in the actual inputs $a$. If the mixed and the natural inputs have different formats (Definition~\ref{p03b:alg-joint}), their responses at a common actual reader are compared.

For positive target laws one can use the entire natural table instead of the intraclass differences.

\begin{theorem}[Identifiability of the mixed contrast]\label{c4:alg-F9}
We include the unit coordinate for the bias in $a_x$. Let $H=(\sqrt{w_x}a_x)_x$, $L^*=(\sqrt{w_x}\ell_x^*)_x$, where $\ell_x^*$ are the independently defined centered logarithms of the true laws. For the table $D$ of Theorem~\ref{c4:alg-E11} put
\[
 C_*=H^+D,\quad U_*=(I-HH^+)D,\quad T_*=L^*C_*.
\]
Here $U_*$ is the part of the mixed contrasts not covered by the natural table, and $T_*$ is the contrast that the true language table requires. Then
\begin{enumerate}
\item the response on the mixed contrasts decomposes as follows:
\begin{equation}\label{c4:alg-F7}
 WD=(WH-L^*)C_*+T_*+WU_* ;
\end{equation}
\item under a lower bound $\mu>0$ of the Hessian on the centered subspace along the natural segments from the target to the actual logits
\begin{equation}\label{c4:alg-F8}
 \sqrt{B_{\rm act}}\leq
 \sqrt{2L_N/\mu}\|C_*\|_{\rm op}+\|T_*+WU_*\|_F ;
\end{equation}
\item if the set of free centered readings $W$ with $WH=L^*$ is nonempty and the space of output contrasts is nonzero, then
\begin{equation}\label{c4:alg-F9-eq}
 WD=0\ \text{for all such }W
 \quad\Longleftrightarrow\quad U_*=0,\ T_*=0 .
\end{equation}
\end{enumerate}
\end{theorem}
$T_*$ is determined by the true language table and the actual geometry of the natural inputs, independently of the correctness of the mixed output. For zero target probabilities infinite logits are not introduced, and the criterion~\eqref{c4:alg-E12} remains. For a tied matrix only the complete admissible parametric contract applies, and not the assumption of a free change of $W$.

The same computation allows one to single out the necessary coverage for changes of the already formed joint group $A$, with the other arguments unchanged.

\begin{proposition}[Affine criterion of the joint donor contrast]\label{c4:alg-H6}
We use the tables $H_A,H_B,P_B,J,L,L^*$ from Proposition~\ref{c4:alg-H1}. Let $D_A$ be the weighted table of actual changes of $A$ with the other data fixed, and $T^*$ the table of independent required centered logit contrasts of these rows. Put
\[
 C=J^+D_A,\quad U_A=(I-JJ^+)D_A,\quad T_0=L^*P_BC.
\]
Here $U_A$ is the part of the changes of $A$ not covered by the unexplained part of the natural table, and $T_0$ is the contrast that the true table gives on these changes. Then
\begin{enumerate}
\item the deviation of the response from the required contrast decomposes as follows:
\begin{equation}
 W_AD_A-T^*=(L-L^*)P_BC+(T_0-T^*)+W_AU_A;
       \label{c4:alg-H4}
\end{equation}
\item it is bounded by the natural excess risk and the uncovered part:
\begin{equation}
 \|W_AD_A-T^*\|_F
 \leq\sqrt{2L_N/\mu}\|C\|_{\rm op}
       +\|(T_0-T^*)+W_AU_A\|_F;\label{c4:alg-H5}
\end{equation}
\item for a nonempty set of exact free affine readings with $L=L^*$ and a nonzero space of output contrasts
\begin{equation}\label{c4:alg-H6-eq}
 W_AD_A=T^*\ \text{for all such readings}
 \quad\Longleftrightarrow\quad
 \operatorname{im}D_A\subseteq\operatorname{im}J,\ T_0=T^*.
\end{equation}
\end{enumerate}
\end{proposition}
The proofs of Theorem~\ref{c4:alg-F9} and Proposition~\ref{c4:alg-H6} are given in Appendix~\ref{c4:alg-cover-proof}. The natural rows can determine a mixed contrast jointly, without a separate natural witness for each physical mixed configuration. The conditions do not assert the freedom of the matrices under their parametric tying and do not replace the verification of the formation of $A$. For the passage to probabilities the natural error of the original reader is added and the Lipschitz property of softmax is applied. The softmax of a difference of logits is not a difference of probabilities.

The error of an affine reader is made up of the contributions of two groups and their covariance. The following proposition shows how a mixed input changes this error.

\begin{proposition}[Joint compensation under affine reading]\label{c4:alg-H7}
Let, for a fixed context and natural class $s$, the read contributions $X=W_AA$, $Z=W_BB$ have means $x_s,z_s$, variances $V_X(s),V_Z(s)$ and covariance $C_s=\mathbb E\langle X-x_s,Z-z_s\rangle$. For the true target $\ell_s^*$ denote $m_s=x_s+z_s+b_0-\ell_s^*$. Here $m_s$ is the bias of the mean response relative to the target, and $E_{\rm nat}(s)$ and $E_{\rm mix}(s,t)$ are the mean squares of the error of the response on natural and on mixed inputs.
\begin{enumerate}
\item The natural error decomposes as follows:
\begin{equation}\label{c4:alg-H7-eq}
 E_{\rm nat}(s)=\|m_s\|^2+V_X(s)+V_Z(s)+2C_s .
\end{equation}
\item If a mixed admissible protocol preserves the marginal laws of the contribution $X$ from $s$ and of $Z$ from $t$, the target law remains $\ell_s^*$, and $\Delta z=z_t-z_s$, then
\begin{align}
 E_{\rm mix}(s,t)-E_{\rm nat}(s)
 &=2\langle m_s,\Delta z\rangle+\|\Delta z\|^2\\
 &\quad+V_Z(t)-V_Z(s)+2(C_{s,t}^{\rm mix}-C_s),
 \label{c4:alg-H8}
\end{align}
where $C_{s,t}^{\rm mix}$ is the covariance of the read contributions in the actual mixed protocol.
\end{enumerate}
\end{proposition}
\begin{proof}
In each case we expand the square with respect to the conditional means. The single centered terms vanish upon averaging; the mixed term is preserved.
\end{proof}
Therefore the smallness of the natural spread of the complete response does not require the smallness of each contribution. The destruction of their dependence can change the mixed response. The preservation of the mean, variance, and covariance of the retained contribution suffices for the preservation of this quadratic error only in the given affine contract, and not for an arbitrary nonlinear function.

Under the substitution of the group $A$ from a donor, the change of the response of an affine reader depends only on the read difference of the remaining arguments. Therefore physically different remainders can be functionally equivalent.

\begin{proposition}[Functional equivalence of donor remainders]\label{c4:alg-H9}
For the same affine reader, for an admissible mixed input $(a_d,b_r)$ and a natural donor row $(a_d,b_d)$ with the same independent target
\begin{enumerate}
\item the change of the response equals the read difference of the remainders:
\begin{equation}\label{c4:alg-H9-eq}
 \ell(a_d,b_r)-\ell(a_d,b_d)=W_B(b_r-b_d);
\end{equation}
\item for fixed marginal laws $\nu_{s,u},\nu_{t,u}$ of the remainders the minimal mean-square cost of the right-hand side over all free couplings equals
\begin{equation}\label{c4:alg-H10}
 W_2^2((W_B)_*\nu_{s,u},(W_B)_*\nu_{t,u}),
\end{equation}
where $W_2$ is the quadratic transport distance;
\item if the marginal of the natural donor is dominated by $c_dw$, then for a fixed admissible protocol $\lambda$
\begin{equation}\label{c4:alg-H11}
 \sqrt{D_{\rm mix}^{\rm prob}}\leq\sqrt{2c_dL_N}
       +\sqrt{\mathbb E_\lambda\|W_B(B_r-B_d)\|^2}.
\end{equation}
\end{enumerate}
The equality of item~2 refers to a finite catalog: any coupling of the read values lifts by conditional sampling of the physical remainders within the corresponding preimages. Under physical admissibility constraints this quantity is a lower bound of the minimum, and not an upper estimate of the actual protocol. Here $D_{\rm mix}^{\rm prob}$ is the mean over the protocol of the squared deviation of the probabilities on the mixed input from the target law.
\end{proposition}
The proof is given in Appendix~\ref{c4:alg-cover-proof}. When the laws of the read remainders coincide and the corresponding coupling is admissible, the second term can be zero although the physical remainders differ. For a general nonlinear response $G(a,b)$ an analogous exact coincidence follows only under an independently established actual factor $r(b)$ through which all influences of $b$ pass for the necessary $a$. Its universal existence is not assumed. For recursive use the descent of the relation and the lifting of each subsequent operation by Theorem~\ref{p03b:alg-rel-desc} are required.

\subsection{Limits of inference from trainedness}\label{c4:limits}

In this subsection we determine what can and what cannot be inferred from the sole fact of trainedness. Subsubsection~\ref{c4:r-stationarity} compares the stationarity of the risk with the accuracy of the prediction at chosen levels (Theorem~\ref{c4:t160}). Subsubsection~\ref{c4:r-two} is built on a finite language: two computations give one and the same table of predictions but use an intermediate result differently (Proposition~\ref{c4:t21}, Theorem~\ref{c4:t22}, Corollaries~\ref{c4:t23} and~\ref{c4:t33}). Subsubsection~\ref{c4:r-reach} shows that training can arrive at each of these computations (Theorems~\ref{c4:t36} and~\ref{c4:t37}), and Subsubsection~\ref{c4:r-risk} compares the deterioration of the risk after the removal with the directional effect (Theorem~\ref{c4:t141}).

\subsubsection{What stationarity gives}\label{c4:r-stationarity}
The trained transformer (Definition~\ref{p04:o5}) is at a stationary point of the risk. To find out what follows from this for the prediction, we must name the accuracy of the prediction at a separate level of the hierarchy of observations.

\begin{definition}[Accuracy at a level]\label{c4:r-levels}
On finite inputs $X$ with a positive measure $\mu$ and outcomes $Y$
consider nested partitions of the outcomes $C_0,\ldots,C_n$ from coarse
to fine, with $C_0$ constant, that is, the hierarchy of observations of Definition~\ref{p01:d19}. Denote by $\mathcal P_j$
the \emph{accuracy} of the conditional prediction of $C_j$ given the data $X,C_{j-1}$: the condition that the prediction of the model for $C_j$ given the data $X,C_{j-1}$ coincides with the true conditional law.
\end{definition}

If the reader sees only $Z=f_\theta(X)$ and $C_{j-1}$, then the excess
risk at the step equals
\[
 I(C_j;X\mid Z,C_{j-1})+
 \mathbb E D\big(p(C_j\mid Z,C_{j-1})\|q(C_j\mid Z,C_{j-1})\big).
\]
This is obtained by inserting the true conditional law given $Z,C_{j-1}$
into the logarithm of the ratio, as in Theorem~\ref{c4:t90}. For accuracy both terms must vanish.
For calibration it remains to check the first.

Stationarity means that the relative deviation of the true law from the prediction is orthogonal to all admissible directions of change of the logarithm of the prediction. Accuracy at the levels from a set $J$ means orthogonality to another subspace. The following theorem compares these two subspaces.

\begin{theorem}[Tangent directions of the prediction]\label{c4:t160}
Fix the parameters, a positive law $q$, and two-sided
admissible variations $v$. In $L^2(\mu q)$ put
\begin{align*}
 \mathcal U&=\{f:\mathbb E_q[f\mid X]=0\},&
 \mathcal S&=\operatorname{span}\{D_v\log q\},\\
 \Pi_j f&=\mathbb E_q[f\mid X,C_j],&
 W_J&=\bigoplus_{j\in J}\operatorname{im}(\Pi_j-\Pi_{j-1}).
\end{align*}
Here
\begin{itemize}
\item $\mathcal U$~--- are the functions with zero conditional mean at a given input;
\item $\mathcal S$~--- are the tangent directions of the prediction generated by admissible variations;
\item $\Pi_j$~--- is the conditional mean given the known input and the observation $C_j$;
\item $W_J$~--- is the sum of the contributions of the levels from the set $J$.
\end{itemize}
Then
\begin{enumerate}
\item for all positive true laws $p$ the stationarity
of the logarithmic risk implies $\mathcal P_j$ for all $j\in J$
if and only if $W_J\subseteq\mathcal S$;
\item the converse implication for all $p$ is equivalent to $\mathcal S\subseteq W_J$.
\end{enumerate}
\end{theorem}
\begin{proof}
Differentiating the normalization, we obtain $\mathcal S\subseteq\mathcal U$.
For $r=p/q-1\in\mathcal U$ we have
\[
 dR(v)=-\langle r,D_v\log q\rangle,\qquad
 \Pi_jr=p(C_j\mid X)/q(C_j\mid X)-1.
\]
Therefore stationarity means $r\perp\mathcal S$, and accuracy
at all chosen levels means $r\perp W_J$. The inclusions are sufficient.

\textit{Item~1.} If $w\in W_J\setminus\mathcal S$, then
$u=(I-P_{\mathcal S})w\in\mathcal U$ is orthogonal to $\mathcal S$,
but $\langle u,w\rangle=\|u\|^2>0$. For sufficiently small $t\ne0$
the law $p=q(1+tu)$ is positive and normalized at each input.
It refutes the first implication.

\textit{Item~2.} Interchanging the subspaces
gives the necessity for the second implication.
\end{proof}

The condition on all laws is essential. For $p=q$ both checks pass
for any subspaces. The following example shows that for a fixed $p$ one check does not replace the other.

\begin{example}
Consider one input, three outcomes, and
$q=\operatorname{softmax}(\theta v)$ at $\theta=0$, $v=(1,-1,0)$.
Let the first level single out the class $\{1,2\}$ and its complement.
Its direction $(1,1,-2)$ is orthogonal to $v$.
For $p=(5/12,5/12,1/6)$ the derivative is zero, but the mass of the first
class equals $5/6$ instead of $2/3$. For $p=(5/12,1/4,1/3)$
the mass is correct, but the derivative equals $-1/6$.
\end{example}

Both checks leave open the way in which the prediction is obtained.

\subsubsection{One law and two ways of computing}\label{c4:r-two}
The relation between the successive appearance of pairwise and triple
dependencies and their use in prediction was studied on
cyclic tasks by Arora and coauthors \cite[Secs.~2.2, 4.1--4.2 and Fig.~3]{c4-arora}, using a functional decomposition and interventions at a chosen position. For a conclusion about the actual use of the record on the entire boundary, control of the remaining paths through which live arguments are passed is additionally required.
Here one can specify the complete table of responses and compare different ways
of obtaining it. The following definition fixes two prefixes, the contrast of the prediction, and the computations that produce it.

\begin{definition}[Two prefixes and the removal contrast]\label{c4:r-two-def}
Consider three independent signs $u,v,w$. In the first prefix $x_1$
$u,v$ are already known. In the second $x_2$ the sign $w$ is added to them.
Let $\chi=uv$, $\tau=\chi w$. The eight second prefixes are distinct,
and all four first ones have the same length and end with a common word.
Let $Y$ be the fixed difference of the logits of two responses in the chosen
units. Denote its value after the removal by $Y^-$; the component $\chi$ is removed from all live arguments of the prefix before $w$ arrives. Denote
\[
 \alpha=\mathbb E[\tau Y(x_2)]>0,\qquad
 \beta=\mathbb E[\tau Y^-(x_2)],\qquad j=\alpha-\beta .
\]
Here $\alpha$ is the natural contrast of the response along $\tau$, $\beta$ is the same contrast after the removal, and $j$ is the effect of the removal.

A \emph{causal program with local updates and prefix averages} is a sequence of blocks each of which either transforms the state of each position separately or writes into a position the mean of the values over its prefix. Such blocks are causal with respect to full prefix dependence (Definition~\ref{ltint:p00:causality}).
\end{definition}

The specific language is constructed in Subsection~\ref{c4:resource}. In this one-dimensional case $j$ is~\eqref{c4:effect}, and the strengthened
sign is determined by the quantity $\alpha/2-\beta$.

\begin{proposition}[Two computations on a finite language]\label{c4:t21}
Let $\mathcal P$ contain all admissible prefixes up to a fixed
length bound, including the initial symbol, and let any finite table of logits
with the stated $\alpha>0$ be given on them.
In a causal program with local updates and prefix
averages it can be obtained both with $\beta=0$ and with $\beta=\alpha$.
\end{proposition}
\begin{proof}
We provide six successive blocks with separate write regions.
The first obtains the inverse length of the prefix as the mean
of the indicator of the initial symbol. In the second we locally encode
the pair of the position number and the token by a separate basis vector.
The third averages these vectors. The resulting code $b(p)$ distinguishes all
prefixes, since the carrier recovers each position.
One can encode the initial symbol by zero. Before this aggregation the messages
depend only on the position and one token. In the example the two roles are given
by different tokens, and the projections of these messages onto $\chi$ are zero.

In the fourth block, from $b(p)$ we write $h(p)=\chi$ at the points $x_1$
and zero at the others. The fifth passes on the mean $a$ of the values of $h$.
At $x_2$ we have $a=\chi/|x_2|$, and after the removal $a^-=0$.
The code $b$ is preserved. Therefore the eight changed pairs $(b,0)$
are distinct from one another and different from all natural pairs.
In the sixth block we set the original table on the natural pairs
and a common constant response on the changed ones. We obtain $\beta=0$.
Any such finite assignment is realized by interpolation by a linear
form separating a finite set.

In the second program the fourth and fifth writes are zero, and the sixth
depends only on $b$. All live arguments across the boundary are preserved under
the removal, hence $\beta=\alpha$.
\end{proof}

To compare the mechanisms one must ensure the exact coincidence
of the responses. Alcalde, Fantuzzi, and Zuazua proved exact interpolation
of a finite sample of sequences under conditions of distinguishability of tokens
\cite[Condition~1.5, Thm.~1.8]{c4-alcalde}. Here tokens
may repeat within one sequence. In addition, one must specify the responses under changes of the
internal messages. Therefore we interpolate the features
computed by the causal program on both sets of inputs.

\begin{theorem}[Exact coincidence of predictions]\label{c4:t22}
Both programs are realizable, with respect to their natural and the indicated changed
responses, in one finite smooth causal transformer with six
independently parametrizable blocks, normalization before the subblocks,
a common position scheme, and an independent linear output.
\end{theorem}
\begin{proof}
We use the construction of Appendix~\ref{c4:b-1-b-3-b-12-b-13}.
Instead of the logits the sixth block approximates distinct basis vectors
for all the necessary nodes. The matrix of their actual normalized
features after common calibration tends to the identity, including the
eight changed rows of the first program. For a finite sufficiently
small scale it is invertible. Multiplying the table of logits by the inverse
matrix on the side of the node index gives the exact output.
For the two programs we take common sizes, padding the smaller blocks with zeros.
\end{proof}

The table of probabilities of the two programs is one and the same, so external observation does not distinguish them.

\begin{corollary}[External criterion]\label{c4:t23}
No functional of the complete table of probabilities on $\mathcal P$
distinguishes these two mechanisms.
\end{corollary}
\begin{proof}
The tables coincide row by row, including on prefixes to which
the training law assigns zero mass.
\end{proof}

A similar question arises when the researcher sees only a part of the
possible substitutions. Kadu and coauthors \cite[Thm.~2]{p03b-kadu2026}
describe polynomials that vanish on two families of such inputs.
In our finite example it suffices to consider the freedom of choosing the
linear output on the additional rows.

\begin{corollary}[Coincidence of states]\label{c4:t33}
One can preserve even all natural intermediate states and
all natural logits while assigning any two finite values of $\beta$.
\end{corollary}
\begin{proof}
We leave the internal blocks of the first program fixed.
In the eight changed rows we assign the contrast $\beta\tau$,
preserving the natural rows. Only the linear output varies.
In particular, the separate recognition of the classes $\chi$ on natural
contexts can be exact for both readers.
\end{proof}

\begin{remark}\label{c4:t35-t38}
Equality on natural inputs does not specify the alignment of the complete
system with the marked interventions. Preserving the reader and the metrics
under a change of coordinates, we also preserve the sign. An independent replacement of the reader
itself in Corollary~\ref{c4:t33} permits a change of sign.
\end{remark}

\subsubsection{Attainment of different mechanisms in training}\label{c4:r-reach}
Corollary~\ref{c4:t33} gives exact solutions with different values of $\beta$. In this subsubsection we show that gradient training on the complete law can arrive at each of them: the set of optima near them is smooth (Theorem~\ref{c4:t36}), and solutions with opposite signs have their own basins of attraction (Theorem~\ref{c4:t37}).

\begin{theorem}[Local set of optima]\label{c4:t36}
Assign positive weights on all $p\in\mathcal P$ and strictly
positive target laws with $\alpha>0$. Let $O$ be the output vocabulary. Near each
of the exact solutions of Corollary~\ref{c4:t33}
\begin{enumerate}
\item the set of minima of the
excess risk $L$ is smooth and has codimension
$|\mathcal P|(|O|-1)$;
\item all critical points in this neighborhood lie on this set;
\item the kernel of the Hessian at each of them equals the tangent space.
\end{enumerate}
\end{theorem}
\begin{proof}
Let $F$ map all parameters to the space of centered
natural logits $\mathcal Y$, and let $y_*$ be the centered
logarithms of the target probabilities. In the proof of
Theorem~\ref{c4:t22} the variations of the independent output already cover
$\mathcal Y$. The surjectivity of $dF$ is preserved locally.
We write $L=\ell\circ F$, where $\ell$ is the weighted sum of divergences
from the softmax laws. On $\mathcal Y$ its Hessian is positive
definite as a sum of variances over rows with positive weights.

\textit{Item~2.} Consequently, $\nabla L=0$ is equivalent to $F=y_*$ by the injectivity
of $dF^*$.

\textit{Item~1.} We apply the regular level set theorem.

\textit{Item~3.} On this level
$\nabla^2 L=dF^*\nabla^2\ell\,dF$, which gives the statement on the kernel.
\end{proof}

\begin{theorem}[Two basins of attraction]\label{c4:t37}
Under the conditions of Theorem~\ref{c4:t36}, with simultaneous training of all
parameters on the complete law,
there exist two nonempty open regions of initial conditions
with $L>0$ from which the gradient flow and gradient descent
with a sufficiently small constant step converge to an exact prediction
with opposite strict signs of $\alpha/2-\beta$.
\end{theorem}
\begin{proof}
Choose solutions with $\beta=0$ and $\beta=\alpha$. By continuity
in a closed ball of radius $r$ around each, the sign
and $\alpha>0$ are preserved. We shrink the balls so that $\|dF^*v\|\ge s\|v\|$,
$s>0$, and on a convex neighborhood of the image $\nabla^2\ell\ge hI$, $h>0$.
From strong convexity it follows that
$\|\nabla\ell\|^2\ge2h\ell$ (we minimize the quadratic lower
bound). Hence $\|\nabla L\|^2\ge2cL$, $c=s^2h$.
This is the local Polyak--\L{}ojasiewicz condition
\cite[Thm.~1]{ltint-training-karimi2016}. Such a derivation from a lower
bound on the singular value of the Jacobian for a quadratic loss is given
in~\cite[Thm.~1]{c4-liu}. For the logarithmic loss the
lower bound of the curvature on the centered logits is used here.

For the flow, before leaving the ball $L_t\le L_0\exp(-2ct)$ and the length
is at most $2\sqrt{L_0}/\sqrt{2c}$ by differentiating $\sqrt L$.
For a step $\eta$ choose $H\ge c$ bounding the norm of the Hessian,
and $\eta H\le1/2$. From the half ball the step stays in the full one,
since the gradient at the center is zero. By Lemma~\ref{p04:o4}
\[
 L^+\le L-\eta\|\nabla L\|^2/2\le(1-\eta c)L,\qquad
 \sqrt L-\sqrt{L^+}\ge\tfrac{\sqrt{2c}}4\|\theta^+-\theta\|.
\]
We start at a distance less than $r/4$ from the center, with
$4\sqrt{L_0}/\sqrt{2c}<r/4$. Summation keeps all iterates
in the half ball. In both cases the length is finite, the limit exists
and has zero risk. After excluding the zero level, nonempty
open sets remain by the surjectivity of $dF$.
\end{proof}

For the second solution $j=0$. To obtain a strictly negative $j$,
we assign $\beta=2\alpha$ in Corollary~\ref{c4:t33}. The same argument
gives an open region with this sign. A multidimensional variant is given
in Appendix~\ref{c4:negative}.

\subsubsection{Change of risk after removal}\label{c4:r-risk}
The deterioration of the prediction and the directional effect compare different quantities. In this subsubsection we determine their relation on a cyclic task, where the true law is given by a single contrast.

\begin{definition}[Cyclic task]\label{c4:r-cyclic}
Consider independent uniform $u,v,c$ in $\mathbb Z/k\mathbb Z$,
$k\ge2$, $s=u+v$, and the class space $H$ of all centered
functions of $s$. Denote by $\bar e$ the mean of the basis vectors.
For $d>0$ put
\[
 T_*=d(e_{s+c}-\bar e),\qquad
 p_*=\operatorname{softmax} T_*=\bar e+\gamma T_*,\qquad
 \gamma=\frac{\exp d-1}{d(\exp d+k-1)}.
\]
Here $T_*$ are the centered target logits, $p_*$ is the true law, and $\gamma$ is the coefficient with which this law is linearly expressed through $T_*$.
\end{definition}

The projector $Q=Q_H$ preserves $T_*$. We use the centered logits
$Y,Y^-$ on these $k$ alternatives and the corresponding probabilities
$q,q^-$. In a larger vocabulary one takes the conditional law among the
alternatives, taking into account their true mass, in passing to the complete risk.

\begin{theorem}[Cost of removal and sign]\label{c4:t141}
Let $R=\mathbb E D(p_*\|q)$, $R^-=\mathbb E D(p_*\|q^-)$,
$\Phi(y)=\log(k^{-1}\sum_i\exp y_i)$, $D_0=Q(Y-Y^-)$,
$a=\|QY\|>0$ and $d_{\rm TV}^2=\mathbb E\operatorname{TV}(q,q^-)^2$. Here $R$ and $R^-$ are the risks before and after the removal, $\Phi$ is the normalizing function of softmax, $D_0$ is the joint part of the change of logits, and $d_{\rm TV}$ is the root-mean-square total variation distance between the predictions before and after the removal. Then
\begin{enumerate}
\item the effect and the increase of the risk are connected by an identity and an inequality
\begin{align*}
 \gamma a j_H
 &=R^--R-\mathbb E[\Phi(Y^-)-\Phi(Y)]
   +\gamma\langle QY-T_*,D_0\rangle,\\
 R^--R&\ge 2(d_{\rm TV}-\sqrt{R/2})_+^2-R ;
\end{align*}
\item in particular, for $d_{\rm TV}>\sqrt{2R}$ the risk increases;
\item if in addition $\mathbb E\Phi(Y^-)\le\mathbb E\Phi(Y)$
and the increase of the risk exceeds $\gamma\|QY-T_*\|\|D_0\|$, then $j_H>0$.
\end{enumerate}
\end{theorem}
\begin{proof}
\textit{Item~1.} We subtract the two expressions for the cross-entropy. The contribution of the uniform
part $p_*$ is zero by centeredness, and the remaining linear
term equals $\gamma\langle T_*,D_0\rangle$. We add and subtract
$\gamma QY$ in the inner product. For the second estimate we apply
the triangle inequality through $p_*$ and Pinsker's inequality, obtaining
$d_{\rm TV}\le\sqrt{R/2}+\sqrt{R^-/2}$.

\textit{Items~2 and~3.} They follow from item~1.
\end{proof}

The condition on $\Phi$ holds, for example, if the changed logits
are convex combinations of the natural ones preserving the total
weights of each row. This follows from the convexity of $\Phi$.
For $Y=T_*$, $Y^-=2T_*$ the risk grows, but $j_H=-a$.
Therefore the term with $\Phi$ cannot be omitted.

\subsection{Two steps on a finite language}\label{c4:resource}

In this subsection we construct a finite language on which the second operation uses the result of the first, and we determine when a trained transformer is forced to use this result. Subsubsection~\ref{c4:r-language} describes the language and two predictive contrasts (Definition~\ref{c4:r-language-def} and Lemma~\ref{c4:t01}). Subsubsection~\ref{c4:r-variation} estimates how much variation of the complete state is available to the reader (Theorems~\ref{c4:t74} and~\ref{c4:t75}) and gives a sufficient condition for use (Theorem~\ref{c4:t169}). Subsubsection~\ref{c4:r-threshold} shows that these conditions are reached in finite training time (Theorem~\ref{c4:t170}), and Subsubsection~\ref{c4:r-competition} compares the use of the result with direct reading along the bypass branch (Theorems~\ref{c4:t119}--\ref{c4:t121} and Corollary~\ref{c4:t122}).

\subsubsection{From word meanings to two predictions}\label{c4:r-language}
The language is constructed so that the first step computes the sign $\chi=uv$ from two roles, and the second step computes the sign $\tau=\chi w$ from the result of the first and a new word. Both signs affect the probabilities of the next words, so an exact prediction requires computing them.

\begin{definition}[Finite language of two steps]\label{c4:r-language-def}
Let the relation $E$ map each object of a four-element cycle
to the next one modulo four. We choose the object $0$ for $u=1$ and $2$
for $u=-1$. The noun phrase points to its direct image for $v=1$
and to its inverse image for $v=-1$. We obtain the object $1$ for $\chi=uv=1$
and $3$ for $\chi=-1$. The roles are given by different words of a fixed
template. Both are equiprobable and independent.

The first prefix $x_1$ ends with words stating that the named
object is ``linked''. Next comes ``along'' with probability $3/4$ for $\chi=1$
and $1/4$ for $\chi=-1$. Otherwise comes ``back'', then
``along'', and the phrase ends with a fixed admissible continuation. In the direct branch
the relation $E$ connects the first object with the object $2$ for $w=1$
and with $0$ for $w=-1$. The sign $w$ is chosen independently and equiprobably.
The statement obtained by the end of $x_2$ is true exactly when $\tau=\chi w=1$.
The next word ``and'' has probability $3/4$ for a true statement
and $1/4$ for a false one. After it follows a fixed statement,
and the other alternative is the end of the text. The input contains ordinary words
and does not contain ready values of $\chi,\tau$.
\end{definition}

The accuracy of the prediction of the next word at two places of the text is measured by two logit contrasts. The lemma shows that a small excess loss forces both contrasts to be large.

\begin{lemma}[Two predictive contrasts]\label{c4:t01}
Let $k=\log3$, and let $Y_1,Y_2$ be the logarithms, divided by $k$,
of the ratios of the probabilities of ``along'' to ``back'' and of ``and'' to the end of the text.
Put
\[
 \alpha_1=\mathbb E[\chi Y_1],\quad
 \alpha=\mathbb E[\tau Y_2],\quad
 \ell(t)=\log(1+\exp(kt))-\tfrac34 kt,\quad
 \varphi(t)=\ell(t)-\ell(1).
\]
Denote by $\Delta_1,\Delta_2$ the mean conditional excesses
of the logarithmic loss on four and eight equiprobable probes,
and by $\Delta$ the excess of the total loss on a random text. Here $\alpha_1$ and $\alpha$ are the contrasts of the prediction along the signs $\chi$ and $\tau$, $\ell$ is the loss on a pair of alternatives as a function of the contrast, and $\varphi$ is its excess over the minimum. Then
\begin{enumerate}
\item $\Delta_1\ge\varphi(\alpha_1)$ and $\Delta_2\ge\varphi(\alpha)$;
\item $\Delta\ge\Delta_1+\Delta_2/4$;
\item for $0<s<1$ the inequality $\Delta_i<\varphi(s)$ implies that $s$ is exceeded
by the corresponding contrast.
\end{enumerate}
\end{lemma}
\begin{proof}
\textit{Item~1.} Let $m$ be the mass of the two alternatives and $t$ the required sign.
The loss equals $\ell(tY_i)-\log m$. By the convexity of $\ell$ we obtain
both estimates.

\textit{Item~2.} Each $x_1$ has weight $1/4$, and each $x_2$ at least
$(1/4)(1/4)(1/2)=1/32$. We apply Lemma~\ref{p04:risk-prefix}.

\textit{Item~3.} The function strictly decreases to its minimum at one.
\end{proof}

Even a single wrong or zero sign costs at least
$\varphi(0)/8>0.016$ on average in its phase. For sufficiently small
losses all signs are correct. It remains to check whether the
result of the first operation participates in the second.

\subsubsection{How much variation is available to the reader}\label{c4:r-variation}
The directional effect of the removal of the result of the first step depends on how much the complete state changes between the classes of $\chi$ and how sensitive the reader is to this. The following definition introduces the response of the reader as a function of the complete state and the coefficient of the result of the first step in this state.

\begin{definition}[Half-difference of responses and coefficient of the result]\label{c4:r-variation-def}
Let $W$ be the complete state at a complete live boundary or an affine function of it through
which both readings, the natural and the changed one, provably pass.
Put
\[
 g(W)=\tfrac12(G_+(W)-G_-(W)),\quad q=\mathbb E[\chi W],\quad
 W^-=W-q\chi,\quad \beta=\mathbb E[\chi g(W^-)] .
\]
Here
\begin{itemize}
\item $G_w$~--- is the reading that returns $Y_2$ in the context $w$;
\item $g$~--- is half the difference of the two responses;
\item $q$~--- is the coefficient of the first result in the complete state;
\item $W^-$~--- is the complete state after the removal of this result;
\item $\beta$~--- is the contrast after the removal.
\end{itemize}
\end{definition}

Averaging first over $w$, we obtain
$\alpha=\mathbb E[\chi g(W)]$. Below $\alpha$ and $\beta$ are estimated through
the spread of the complete state within the two classes of $\chi$.

\begin{theorem}[Variation within classes]\label{c4:t74}
Let $\mathbb E\|W-\mathbb E W\|^2\le R^2$,
$V=\mathbb E\|W-\mathbb E[W\mid\chi]\|^2$, and let $L_n>0,L_a\ge0$
bound the Lipschitz constants of $g$ at the natural and the changed
points respectively. Here $R^2$ is the bound of the total variation of the complete state, and $V$ is its variation within the classes of $\chi$. Then
\begin{enumerate}
\item the natural contrast is bounded as follows:
\[
 \alpha^2\le L_n^2(\|q\|^2+V/2)\le L_n^2(R^2-V/2);
\]
\item the contrast after the removal is bounded as follows:
\[
 \beta^2\le L_a^2 V/2\le L_a^2(R^2-\alpha^2/L_n^2);
\]
\item for $L_n=L_a=L$ the inequality $\alpha>2LR/\sqrt5$ implies $\beta<\alpha/2$.
\end{enumerate}
\end{theorem}
\begin{proof}
The conditional means equal $\mathbb E W\pm q$, hence the total variation
equals $\|q\|^2+V$. Take independent representatives of the opposite
classes. The mean squared distance between them equals $4\|q\|^2+2V$,
and after the removal it equals $2V$. Halves of the mean differences of $g$ give
$\alpha,\beta$. We apply the Cauchy--Schwarz inequality and the corresponding
Lipschitz constants. This gives items~1 and~2, and item~3 is obtained by substitution. For $L_n=0$ we would immediately obtain $\alpha=0$.
\end{proof}

\begin{remark}
For $\alpha=LR>0$ necessarily $V=\beta=0$. Equality is attained
for $W=R\chi e$ and $g(W)=L\langle e,W\rangle$ with a unit $e$.
If $0<LR\le1$ and a binary reading is allowed, the
lower bound $\varphi(LR)$ for the loss is also attained. With a larger margin
a different picture is possible. For $W=(ru,rv)$, $r>0$, $g(x,y)=xy/r^2$ we have
$R=\sqrt2 r$, $L=1/r$ at four points, $q=0$, $\alpha=\beta=1$.
\end{remark}

If the complete state consists of several ports, the contributions of the ports to the sensitivity add up. The following theorem combines them into a single quantity.

\begin{theorem}[Summation over ports]\label{c4:t75}
Let $W=(W_i)$, let $R_i$ bound the root-mean-square deviation of
$W_i$ from the mean, and let it be proved on both groups of points that
\[
 |g(W)-g(W')|\le\sum_i c_i\|W_i-W'_i\|,\qquad c_i\ge0 .
\]
Then
\[
 \alpha^2+\beta^2\le C_{\rm cut}^2,\qquad
 C_{\rm cut}=\sum_i c_i R_i .
\]
Here $C_{\rm cut}$ is the \emph{sensitivity of the boundary}.
\end{theorem}
\begin{proof}
In the norm with the square $\sum_i a_i\|\delta W_i\|^2$, $a_i>0$,
by Theorem~\ref{c4:t74} the right-hand side is at most
$(\sum_i c_i^2/a_i)(\sum_i a_iR_i^2)$. By the Cauchy--Schwarz inequality the minimum
for positive $c_i,R_i$ is attained at $a_i=c_i/R_i$.
For zero values we take a limit, replacing each of the numbers
$c_i,R_i$ in the choice of weights by this number plus $\varepsilon\downarrow0$.
\end{proof}

The bypass branches are included in the sum as well. To estimate $c_i$ from the derivatives
one must control the segments between the compared states.
A large upper bound by itself decides nothing.

If both contrasts are large and the sensitivity of the boundary is bounded, there is no room left for a large $\beta$, and the removal of the result of the first step decreases the contrast of the second.

\begin{theorem}[Use under bounded sensitivity]\label{c4:t169}
Let $0<s<1$, $\Delta_i<\varphi(s)$ in both phases, and
$C_{\rm cut}<\sqrt2 s$.
\begin{enumerate}
\item Then $\alpha_1,\alpha>s$ and
\[
 j=\alpha-\beta>s-\sqrt{C_{\rm cut}^2-s^2}>0 .
\]
\item For $C_{\rm cut}<\sqrt5\,s/2$ also $\beta<\alpha/2$ holds.
\end{enumerate}
\end{theorem}
\begin{proof}
By Lemma~\ref{c4:t01} and Theorem~\ref{c4:t75} we have
$C_{\rm cut}\ge\alpha>s$ and
$|\beta|\le\sqrt{C_{\rm cut}^2-\alpha^2}$. We substitute these bounds.
In particular, $q\ne0$. For $q=0$ the removal would leave all
arguments of the reading unchanged and would give $j=0$.
\end{proof}

\begin{remark}[Numerical example and a check by the expansion]
For $s=0.8$ it suffices that $\Delta_i<0.00468$ and
$C_{\rm cut}\le1.10$. Then $j>0.045$.
There is also another check. For each port we write the expansion in the four
orthogonal functions of two signs
\[
 W_i=W_{i0}+p_i u+r_i v+q_i uv,\qquad
 W_{i0}=\mathbb E W_i,\quad q_i=\mathbb E[uvW_i].
\]
Here $p_i=\mathbb E[uW_i]$ and $r_i=\mathbb E[vW_i]$ describe the
separate roles. On the removed table the last
summand vanishes. If $M_{ij}^g$ bound the blocks of the Hessian
on the parallelogram $W_0+tp+hr$, $|t|,|h|\le1$, then
\[
 \beta=\tfrac14\int_{-1}^1\int_{-1}^1
 D^2g(W_0+tp+hr)[p,r]\,dt\,dh,\qquad
 |\beta|\le\sum_{i,j}M_{ij}^g\|p_i\|\|r_j\| .
\]
This is an identity for the four vertices of a parallelogram
\cite[Prop.~3.2]{p03b-vaidyanathan2026}. Here the increments equal
$2p,2r$, and the factor $1/4$ arises upon averaging over the two signs.
The block bound is obtained by summation over the ports.
For the same losses and a right-hand side of at most $0.6$ we have $j>0.2$.
\end{remark}

\subsubsection{Reaching the threshold in the course of training}\label{c4:r-threshold}
Theorem~\ref{c4:t169} requires small losses and a bounded sensitivity of the boundary at the same time. In this subsubsection we show that training reaches these conditions in finite time if the risk decreases sufficiently fast and the parameters do not move far from the initial point.

\begin{theorem}[Finite-time attainment of accuracy and sensitivity]\label{c4:t170}
In a ball of radius $r$ around $\theta_0$ let $W_i$ and $g_\theta$
be smooth on common compact domains that include all the necessary
states and segments. Let $R_i$ be the actual deviation
in Theorem~\ref{c4:t75}, let $L_i=\sup\|D_{W_i}g_\theta\|$ on these
domains, and let $A_i,B_i$ bound uniformly the norms of
$D_\theta W_i$ in $L^2$ and of $D_\theta D_{W_i}g_\theta$ respectively.
We introduce
\[
 F(d)=\sum_i(L_i(\theta_0)+B_i d)(R_i(\theta_0)+A_i d).
\]
Let $\Delta\ge\omega\max(\Delta_1,\Delta_2)$, $\omega>0$.
On the flow $\dot\theta=-M_t\nabla\Delta$ with $0<M_t\le m_+ I$,
before leaving the ball or reaching the threshold $D$, we assume
\[
 -\dot\Delta\ge2\lambda(\Delta-\delta),\quad
 \lambda>0,\qquad 0\le\delta<D<\Delta_0 .
\]
Put
\[
 d_*=\sqrt{2m_+/\lambda}
   \big(\sqrt{\Delta_0-\delta}-\sqrt{D-\delta}\big).
\]
Here $F(d)$ is the bound of the sensitivity of the boundary at the distance $d$ from the initial point, and $d_*$ is the bound of the length of the path to the threshold.
\begin{enumerate}
\item If $d_*<r$, $D<\omega\varphi(s)$ and $F(d_*)<\sqrt2 s$,
$0<s<1$, then in finite time the conditions
of Theorem~\ref{c4:t169} are reached.
\item There also exists a finite smooth causal profile with an available
direct bypass branch in which, in a finite number of joint gradient
steps on the natural loss in a fixed positive
definite metric, the following are reached:
\[
 \Delta_1,\Delta_2<0.0010,\qquad C_{\rm cut}<1.20 .
\]
\item In particular, for $s=0.9$ we obtain $\alpha_1,\alpha>0.9$,
$j>0.10627$, and all twelve signs are correct.
\end{enumerate}
\end{theorem}
\begin{proof}
\textit{Item~1.} Integrating the derivatives with respect to the parameters and the contraction under centering
give $C_{\rm cut}\le F(\|\theta-\theta_0\|)$. Since
$\|\dot\theta\|^2\le m_+(-\dot\Delta)$, the length of the path up to the threshold
is bounded by the integral
\[
 \int_D^{\Delta_0}\sqrt{\frac{m_+}{2\lambda(v-\delta)}}\,dv=d_*.
\]
The trajectory does not manage to leave the ball, and the time to the threshold is at most
$\log((\Delta_0-\delta)/(D-\delta))/(2\lambda)$.

\textit{Items~2 and~3.} They are proved separately in Appendix~\ref{c4:finite}.
For the numerical substitution $\varphi(0.9)>0.00115$.
\end{proof}

\begin{remark}
Here we speak of the state after a finite number of steps.
In the reference computation of Appendix~\ref{c4:finite} the upper
loss is $p_2\ell(z)$, where $p_2>0$ is the weight of the second phase,
$z=ab+\kappa c$ and $\kappa>0$. With respect to the coefficient $c$ of the bypass branch its
derivative equals $\kappa p_2\ell'(z)$. For $a=b=1$ and
$\kappa c=0.01$ the estimates on $a,z,\kappa c$ hold, although this
derivative is positive. Thus
the stated estimates by themselves do not establish the local
minimality of Definition~\ref{p04:o5}.
\end{remark}

\subsubsection{Competition with direct reading}\label{c4:r-competition}
How does the conclusion change if, instead of a small scale of the bypass branch, we give
both ways of computing the same coefficient? First we present
the result for two classes. Denote by $\beta_e$ the contrast
after the removal performed at the very place where the first result is written.

\begin{theorem}[Equal scales of the paths]\label{c4:t119}
On a prepared finite smooth profile there exist a fixed
number of gradient steps on the natural loss and open sets
of initial parameters and positive definite step matrices
for which all independent groups of parameters are updated and
the following properties hold.
\begin{enumerate}
\item The contrasts and the effect of the removal satisfy the inequalities
\[
 \alpha_1,\alpha>9/10,\qquad |\beta|<1/4,\qquad
 |\beta_e-\beta|<1/16 .
\]
\item On all twelve probes the probability of the preferred token
is above $1/2$.
\item For some $d_h>0$ the absolute value of the coefficient
$\mathbb E[\chi h(x_1)]$ of the marked message increases
from a value less than $d_h/4$ to a value greater than $3d_h/4$.
In particular, one can start from a zero coefficient.
\end{enumerate}
\end{theorem}

For the general case we need a table of prefixes in which the roles of the first step and of the continuation of the second step vary independently, and two contrasts: the lower one by the class of the first step and the upper one by the joint class.

\begin{definition}[Rectangular table of prefixes]\label{c4:r-rect}
Let $X=U\times V$ be a rectangular table
of equal-length prefixes with separate roles, and $\mathcal C$ the
common continuations of one length. On the diagnostic we take the uniform
product measure. The external classes $s=\pi(x)$ and $F(s,c)$ have
strictly positive laws $p_s,q_{F(s,c)}$ on a common finite
vocabulary. The first classes are separated both by the lower law and by
the family of upper responses, the second ones by the upper law.
Denote the centered logarithms by $h_x^*$ and $t_{x,c}$.
We choose unit functions $\xi(x)$ and $\zeta(c)$, where $\xi$ depends
only on $s$ and has zero conditional mean over each role,
and $\mathbb E\zeta=0$. For a fixed linear observation
$\ell$ we require
\[
 \alpha_*=\mathbb E[\xi\zeta\,\ell(t_{x,c})]>0.
\]
Here
\begin{itemize}
\item $s=\pi(x)$~--- is the class of the result of the first step, and $F(s,c)$ is the class of the result of the second step;
\item $h_x^*$ and $t_{x,c}$~--- are the centered logarithms of the lower and the upper target laws;
\item $\xi$~--- is the joint contrast of the first step, and $\zeta$ is the contrast of the continuation;
\item $\alpha_*$~--- is the target contrast of the upper response.
\end{itemize}
\end{definition}

If the lower code serves at the same time as the lower logits, and the upper response is made up of an affine reading of the code and a direct reading along the bypass branch, then the gradient flow from zero selects the solution of minimal norm. The following theorem computes the share of direct reading in this solution.

\begin{theorem}[Share of direct reading]\label{c4:t120}
Let the lower code $h_x$ simultaneously serve as the lower logits,
and let the upper output equal
\[
 Y_{x,c}=A_c(1,h_x)+\kappa d_{x,c},\qquad \kappa>0.
\]
Here $A_c$ is common to all $x$, and $d_{x,c}$ is computed from the original
data independently of $h$. Both sets of coefficients are free
in centered coordinates. Fix $h=h^*$ and form
the matrix $H_*$ with rows $(1,h_x^*)$ and the table $T$ with rows
$(t_{x,c})_c$.
\begin{enumerate}
\item For positive visit weights the gradient flow
from zero in Euclidean coordinates of the upper parameters converges
to the exact solution of minimal norm, in which the contribution of the bypass branch equals
\[
 B_*=\kappa^2(H_*H_*^*+\kappa^2 I)^{-1}T .
\]
\item If the columns of $T$ lie in the image of $H_*$, then for the smallest
positive eigenvalue $\lambda_*$ of the matrix $H_*H_*^*$
\[
 |\beta_*|\le\|\ell\|\,r_*\|T\|_{L^2},\qquad
 r_*=\kappa^2/(\lambda_*+\kappa^2).
\]
\end{enumerate}
Here $\beta_*$ is measured after the removal of $\xi$ from the code while
preserving the inputs of the direct path.
\end{theorem}
\begin{proof}
\textit{Item~1.} The reading matrix with respect to the parameters equals $[H_*,\kappa I]$ and is surjective.
By Lemma~\ref{c4:min-norm} the solution is given by its pseudoinverse.
Multiplying the last rows of the result by $\kappa$, we obtain $B_*$.

\textit{Item~2.} After the removal the first summand of $Y$ has no component $\xi$,
whence $\beta_*=\mathbb E[\xi\zeta\,\ell(B_*)]$.
We apply the Cauchy--Schwarz inequality and the spectral theorem. The Gram matrix
is computed without division by the number of rows. If there is a part
$T_\perp$ outside the image, it passes through entirely, and
$\|B_*\|_{L^2}^2\le r_*^2\|T-T_\perp\|_{L^2}^2+\|T_\perp\|_{L^2}^2$.
\end{proof}

\begin{theorem}[Finite acquisition of the code]\label{c4:t121}
Let all upper prefixes be distinct, each passing through exactly
one distinguished lower prefix. Let the lower rows have free
parameters, and let the relative weight of the upper visits in the natural
law be made sufficiently small with positive weights
within each group. Let
$\alpha_*/2-|\beta_*|>0$; this holds, in particular, if
$\alpha_*/2>\|\ell\|r_*\|T\|_{L^2}$ under the condition on the image. Then in a finite smooth profile with joint training
\begin{enumerate}
\item there are possible
arbitrarily small errors on both tables and a strict strengthened
sign preserved under early removal;
\item both properties, for fixed
positive tolerances, hold on an open set of initial
parameters and step metrics.
\end{enumerate}
\end{theorem}

\begin{corollary}[Any finite number of classes]\label{c4:t122}
For the cyclic task of Theorem~\ref{c4:t141}
\begin{enumerate}
\item one can achieve
$\beta_*/\alpha_*=\kappa^2/(kd^2+\kappa^2)$;
\item already for
$\kappa=d=1$ the condition of Theorem~\ref{c4:t121} holds for all $k\ge2$.
\end{enumerate}
\end{corollary}
\begin{proof}
Take the lower logits $h_s=h_0+d(e_s-\bar e)$, where the common background $h_0$
is orthogonal to the differences of the names. The upper logits are obtained by a cyclic
shift of the part depending on the name, with an admissible common background.
On centered functions of $s$ the matrix $H_*H_*^*$ equals $kd^2 I$,
since each class is repeated $k$ times. Take an even centered
function $f$ of unit norm, for example a normalized cosine.
For $\xi=f(u+v)$, $\zeta=f(c)$ and reading the logit of the name zero
$\alpha_*=d\mathbb E[f(s)f(c)\mathbf1_{\{s+c=0\}}]=d/k$.
The common background vanishes, and the formula of Theorem~\ref{c4:t120} gives item~1. Item~2 is obtained by substitution.
\end{proof}

The proofs of Theorems~\ref{c4:t119} and~\ref{c4:t121} are given
in Appendix~\ref{c4:competition}. In all these constructions the initial
conditions and the way in which the training law allocates
weight among the continuations are important. These constructions do not predict which path
the network will choose under a different initialization or a different visit law. In Chapter~\ref{c5:chapter} we compare the costs of recomputing the
result and of reading its ready value.

\section[Formation and Repeated Use of Semantic Units]{Formation and Repeated Use\\of Semantic Units}
\label{c5:chapter}

One and the same pattern may enter into the composition of many patterns
of higher order. It would seem that it suffices to recognize it
once and then to use the result obtained in all
these cases. Under what conditions does such an organization of computation
arise in a transformer?

Repeated use has an important consequence for the training process
itself. If the result of one computation serves as an argument of
several subsequent operations, then the prediction errors in all these
uses contribute to the training of the common way of recognition.
The theorem on gradient contributions and their balance will allow us to isolate
the part of the training signal that depends on the value of a semantic
unit, and to determine when the individual contributions reinforce one another
and when they cancel one another.

It is here that the possibility of saving the limited resources of
the transformer arises. One and the same correction of the weights may improve the prediction
in many contexts at once. In turn, to acquire a new
use of a semantic unit it is sometimes enough to learn to read
the existing record of its value. We compare the acquisition cost of such
reading with the acquisition cost of the whole computation anew. In both
cases the cost is measured by the magnitude of the required change of the weights.

We investigate how new directions arise in the space of internal
representations in the course of accommodation. Then, having fixed the
parameters of the transformer, we trace the formation of a semantic unit
during text processing. We establish at which step of the computation a distinction essential
for the language first becomes accessible to linear reading.

How can one determine whether the next operation has made use of it?\footnote{A closely related question
of whether correct decoding suffices for the next step
is studied for transformers with a repeated block
in~\cite[Sect.~1 and Appendix~E.3]{c5-wang}.}
Deleting the record alone is not sufficient to answer this question.
The very execution of the operation may depend on its presence, although the value
is in this case computed anew from the initial data. We replace the record of one
value by the record of another, keeping the remaining data, and trace
how the result changes. This will make it possible to assess the contribution of each of the two
ways of computing and, under certain conditions, to identify the act of reading itself.

Along with the acquisition cost, we consider the cost of execution.
The closer the price of reading is to its theoretical lower bound, the
smaller the upper bound we have obtained for the contribution of repeated recognition.
We determine under what conditions the saving of resources forces the transformer
to use a previously formed value.

Prediction accuracy alone is not sufficient for such a conclusion.
We show that even when the predictions coincide completely, the deletion of
one and the same record may in one case weaken the semantic
distinction at the output and in another~--- strengthen it. Finally, we establish
under what conditions an operation, once acquired, is preserved
in the course of further training.

The chapter is organized as follows. Subsection~\ref{c5:signal} introduces the risk, the final state and the sensitivity of the risk to the state on the complete live boundary. It shows that the training signal of an early state is the sum of the prediction errors over all continuations of the prefix, and it describes the joint resource of the parameters and the competition between parts of the language in natural training. Subsection~\ref{c5:element} determines which part of this signal is available to a single element with shared parameters. It also proves that, under a deficit, a local minimum contains no switched-off trainable element. Subsection~\ref{c5:force} introduces the value of the lower unit and the labeled sample. Theorem~\ref{c5:force-thm} singles out, in the gradient contribution, the part that depends on the value, and describes the balance of contributions at a minimum; the statements that follow it compare the cost of acquiring a ready-made representation with the cost of acquiring a new one.

For fixed parameters, Subsection~\ref{c5:birth} finds the event in which a difference of values first becomes accessible to linear reading, and introduces the substitution of the record. Subsection~\ref{c5:measurement} separates the answer of a continuation into the part that follows the record and the repeated recognition; Theorem~\ref{c5:sk1} gives the check by substitution. Subsection~\ref{c5:local} points out the act in which the value is read. Subsection~\ref{c5:budgets} estimates the repeated recognition before the substitution by the laws of the residual. Subsection~\ref{c5:exchange} introduces the cost of reading and determines when the minimum of costs forces the use of the record. Subsection~\ref{c5:limits} shows that an exact prediction does not determine the sign of the participation of the record, and describes what is preserved along the actual training.

\subsection{From Text Continuation to the State of the Prefix}
\label{c5:signal}

In the theorem on the hierarchy of recognition
\ifcsname r@p04:ladder-L\endcsname
(\ref{p04:ladder-L})%
\else
of Chapter~\ref{c4:chapter}%
\fi
\ the closeness of continuation laws makes it possible to compare
the probabilities of upper units. Here we are interested in how errors at different
levels are transmitted to one and the same lower computation.

First, the risk and the final state are introduced (Definition~\ref{c5:s4-1-2}); then the continuation of the computation from the complete live boundary and the sensitivity of the risk (Definition~\ref{c5:s4-3-4}), and undertraining (Definition~\ref{c5:undertrained}). Lemma~\ref{c5:propagation} shows that the sensitivity of an early state is the sum of the errors of all later positions, and Lemma~\ref{c5:t-4-6} decomposes these errors by realizations of the language and by values of a semantic unit. At the end of the subsection the cost of acquisition and natural training are introduced (Definitions~\ref{c5:learning-cost} and~\ref{c5:natural}); Propositions~\ref{c5:alg-C7}, \ref{c5:rr-A} and~\ref{c5:alg-C9} describe the joint resource of the parameters and the competition of parts of the language for a common training step.

The training of a transformer on the texts of a language decreases the logarithmic loss of the prediction of the next symbol, averaged over all unfinished prefixes of texts. The following definition specifies this loss, its average with the weights of the language, and the state vector from which the model makes its prediction.

\begin{definition}[Risk and the final state]\label{c5:s4-1-2}
We fix an architecture profile $\Pi$ of a causal transformer (Definition~\ref{ltint:p00:f01}): a finite causally ordered computation graph, its masks, connections and the length limit. The independent parameters
$\theta$ range over an open set $\Theta\subset\mathbb R^P$.
Denote by $\Xi$ the set of unfinished prefixes (Definition~\ref{p01:ya1}) of positive mass,
including the empty prefix. Only prefixes shorter than the length limit belong to $\Xi$. The prediction is made before the next symbol appears.
For each $\xi\in\Xi$ we put
\begin{align*}
 q_\theta(\xi)&=\operatorname{Out}_\theta(h_\theta(\xi)) &&\text{--- the prediction of the next symbol},\\
 \ell_\xi(q)&=-\sum_{v\in\Sigma}p_\xi(v)\ln q(v) &&\text{--- the logarithmic loss of the prediction $q$},\\
 R(\theta)&=\sum_{\xi\in\Xi}P(\xi)\ell_\xi(q_\theta(\xi)) &&\text{--- the risk},\\
 R_\Pi^*&=\inf_{\theta\in\Theta} R(\theta) &&\text{--- the smallest risk of the profile}.
\end{align*}
Here
\begin{itemize}
\item $P$~--- the number of independent real parameters of the profile;
\item $\Sigma$~--- the alphabet with an end-of-text marker (Definition~\ref{p01:d17});
\item $P(\xi)$~--- the mass of texts with prefix $\xi$;
\item $p_\xi$~--- the conditional law of the next symbol in the language, that is, the law of the one-symbol continuation of the prefix $\xi$ (Definition~\ref{p01:d18});
\item $q$~--- an arbitrary law on $\Sigma$ with positive probabilities;
\item $h_\theta(\xi)\in\mathbb R^d$~--- the \emph{final state}
at the last position, sufficient for the current prediction;
\item $\operatorname{Out}_\theta$~--- a continuously differentiable
output readout (Definition~\ref{ltint:p00:f13}) with positive probabilities.
\end{itemize}
The quantity $R(\theta)$ is called the \emph{risk} of the instance with parameters $\theta$.
\end{definition}

\begin{remark}[Risk per text]
The risk is written per text. Indeed, when the terms of the logarithmic loss
are grouped by prefixes, the coefficient of $-\ln q_\theta(\xi)(v)$
equals $P(\xi v)=P(\xi)p_\xi(v)$. Therefore $\sum_\xi P(\xi)$ equals the expected
length of a text. The end marker is counted if it is generated before stopping.
After the length limit is reached there is no further prediction.
We do not assume that the infimum is attained.
\end{remark}

For the computation of the derivative it is essential to include in the state all paths
along which information can reach the continuation.
The complete live boundary and the complete state on it are given by Definition~\ref{ltint:p00:boundary}, and the derivative of the complete state with respect to the preceding states and the independent parameters is computed by Theorem~\ref{ltint:p00:f08}. Next, we take into account the weights of the continuations that the language specifies, and the grouping of the training signal by semantic units.

To trace how predictions depend on an early step of the computation, we consider the complete live boundary and regard the whole table of states on it as an independent variable. Then the remainder of the computation from the boundary to the final state becomes a map of this table, and the derivative of the risk with respect to it shows how a change of the state at one position affects all predictions.

\begin{definition}[Sensitivity of the complete live boundary]\label{c5:s4-3-4}
Let $\zeta$ be a complete live boundary of the computation (Definition~\ref{ltint:p00:boundary}). Its table contains
all live arguments of the subsequent operations, including the bypass branches. Given prefix consistency of the computations (Definition~\ref{ltint:p00:prefix}), the final state is written in the form
\[
 h_\theta(\xi)=
 \Phi_{\zeta,\xi}\big((y_\zeta(\xi';\theta))_{\xi'\preceq\xi}\big).
\]
Here
\begin{itemize}
\item $y_\zeta(\xi';\theta)\in\mathbb R^{d_\zeta}$~--- the state on the boundary $\zeta$ at the position
of the prefix $\xi'$, that is, at its last position;
\item $d_\zeta$~--- the dimension of the state of a position on the boundary $\zeta$;
\item $\xi'\preceq\xi$~--- the relation of inclusion of $\xi'$ in $\xi$ as a
prefix;
\item $\Phi_{\zeta,\xi}$~--- the \emph{actual continuation} of the computation from the boundary $\zeta$ to the final state of the prefix $\xi$.
\end{itemize}
For fixed parameters of the continuation and the readout we replace the table of
states by an independent variable $y$; its value at the position of the prefix $\xi'$ is denoted by $y(\xi')$. We denote the resulting risk by $R_\zeta(y;\theta)$.
At points of differentiability we put
\begin{align*}
 \delta_\zeta(\xi';\theta)
 &=\left.\nabla_{y(\xi')}R_\zeta(y;\theta)\right|_{y=y_\zeta(\cdot;\theta)}.
\end{align*}
The vector $\delta_\zeta(\xi';\theta)\in\mathbb R^{d_\zeta}$ is called the \emph{risk sensitivity} to the state of the position of the prefix $\xi'$ on the boundary $\zeta$.
\end{definition}

A special case of sensitivity concerns the final state itself. It shows whether, to first order, the prediction of a given prefix improves under a change of its final state, and it is the source of the entire training signal.

\begin{definition}[Undertraining]\label{c5:undertrained}
At points of differentiability we put
\begin{align*}
 g(\xi;\theta)
 &=P(\xi)\left.\nabla_h\ell_\xi(\operatorname{Out}_\theta(h))
                 \right|_{h=h_\theta(\xi)}.
\end{align*}
The vector $g(\xi;\theta)\in\mathbb R^d$ is called the
\emph{undertraining vector of the prefix}~$\xi$. The prefix is \emph{undertrained} if
$g(\xi;\theta)\ne0$.

The \emph{predictive class} of the language is a class of prefixes from $\Xi$ with one and the same predictive factor (Definition~\ref{p01:d25}), and the \emph{manifestations} of the class are the prefixes that belong to it. The predictive class of the language is \emph{undertrained} if
it has an undertrained manifestation.
\end{definition}

The equality $g=0$ means that there is no first-order improvement under
a change of the final state. It is compatible with a positive prediction
error if the readout is not sensitive to the corresponding difference.

A change of the state at the position of an early prefix affects the predictions of all longer prefixes that continue it. Therefore the sensitivity of the early state is the sum of the contributions of all these predictions.

\begin{lemma}[Summation over continuations]\label{c5:propagation}
Let each $\Phi_{\zeta,\xi}$ be continuously differentiable with respect to the table
in a neighborhood of the point under consideration. Then
\begin{equation}\label{c5:chain}
 \delta_\zeta(\xi';\theta)=
 \sum_{\xi\succeq\xi'}
 \big(D_{y(\xi')}\Phi_{\zeta,\xi}\big)^\top g(\xi;\theta).
\end{equation}
Here $D_{y(\xi')}\Phi_{\zeta,\xi}$~--- the derivative of the continuation with respect to the state at the position of the prefix $\xi'$, and the sum is taken over all prefixes $\xi\in\Xi$ for which $\xi'$ is a prefix.
\end{lemma}
\begin{proof}
By the chain rule, each term of the risk gives
the product of the adjoint derivative of the continuation and the derivative of the loss.
By causality (Definition~\ref{ltint:p00:causality}), $y(\xi')$ enters only the terms with $\xi\succeq\xi'$.
\end{proof}

In~\eqref{c5:chain} the ordinary backpropagation of error is at work
\cite[pp.~533--534]{c5-rumelhart}. The terms with $\xi\succ\xi'$ carry
the errors of later positions to the early state. For transformers
with shared weights, such off-diagonal terms of the gradient are considered
in~\cite[Sect.~3.2]{c5-wu-precaching}. A decomposition of the gradient into a direct,
a precached and a shared part is given
in~\cite[Proposition~3.1]{c5-rofin}. To see the origin of the summed
vectors, we decompose them by the manifestations of a pattern in the language.

The undertraining vector of a prefix is the sum of the contributions of the individual realizations of the language that pass through this prefix. If the realizations are grouped by the value of the accumulated unit of one level, we obtain a decomposition by the values of a semantic unit.

\begin{lemma}[Contribution of repetitions]\label{c5:t-4-6}
Let $\Omega_\xi$ be the set of realizations of the language (Definition~\ref{p01:d17}) passing through the prefix
$\xi$, let $\mu_\Omega$ be their original masses, and let $v(\omega,\xi)$ be the next
symbol in the realization $\omega$. The derivatives below are taken at $h=h_\theta(\xi)$.
\begin{enumerate}
\item The undertraining vector is the sum of the contributions of the realizations:
\[
 g(\xi;\theta)=
 \sum_{\omega\in\Omega_\xi}\mu_\Omega(\omega)
 \nabla_h\big[-\ln\operatorname{Out}_\theta(h)(v(\omega,\xi))\big].
\]
\item For each level $k$ of the semantic hierarchy (Definition~\ref{p01:ya3}), the decomposition by the values
$\tau$ of the accumulated unit $E_k$ has the form
\begin{equation}\label{c5:t-4-7}
\begin{aligned}
 g(\xi;\theta)&=\sum_{\tau:m_\xi(\tau)>0}g^\tau(\xi;\theta),\\
 g^\tau(\xi;\theta)&=m_\xi(\tau)\nabla_h
    \Big[-\sum_v p^\tau_\xi(v)\ln\operatorname{Out}_\theta(h)(v)\Big].
\end{aligned}
\end{equation}
Here $m_\xi(\tau)$ is the mass of $\Omega_\xi\cap\{E_k=\tau\}$,
and $p^\tau_\xi$ is the law of the next symbol on this event.
\end{enumerate}
\end{lemma}
\begin{proof}
\textit{Item~1.} In the first sum the mass at the symbol $v$ equals $P(\xi v)$, that is, it coincides with the coefficient of $-\ln\operatorname{Out}_\theta(h)(v)$ in the vector $g(\xi;\theta)$.

\textit{Item~2.} The partition of the same
sum by $\tau$ gives the coefficient $m_\xi(\tau)p^\tau_\xi(v)$
at the pair $(\tau,v)$. All sums are finite.
\end{proof}

If the readout computes the logits linearly, the derivatives from Lemma~\ref{c5:t-4-6} are written explicitly through the difference between the prediction and the law of the language.

\begin{corollary}[Linear logits]\label{c5:t-softmax}
Let $\operatorname{Out}_\theta(h)=\operatorname{softmax}(Wh+b)$, where $W$~--- the matrix of logits and $b$~--- the vector of shifts. Then
\begin{align*}
 g(\xi;\theta)&=P(\xi)W^\top(q_\theta(\xi)-p_\xi),\\
 g^\tau(\xi;\theta)&=m_\xi(\tau)W^\top(q_\theta(\xi)-p^\tau_\xi).
\end{align*}
\end{corollary}
\begin{proof}
The derivative of the logarithm of a sum of exponentials with respect to the logits equals the vector of
normalized exponentials. We apply this identity to the two losses.
\end{proof}

The mass of repetitions multiplies the error vector. The contributions of two frequent continuations
may cancel one another. The decompositions by different levels refer to one
and the same sum, and therefore they cannot be added once more.

The limitedness of the resource, competition for it and the opportunity cost
refer to one actual graph, and not to separate hypothetical
recognizers. The saving obtained by repeated use of an already formed
value may free the possibility of acquiring another value.
We distinguish the execution cost, defined in Subsection~\ref{c5:exchange} through the sensitivity of
reading (Definition~\ref{c5:price}), and the acquisition cost, measured by the admissible change of the parameters.
Neither of them is added as a penalty to the expected risk.

To acquire a new function means to change the parameters so that the function is performed while the functions already acquired are preserved. The measure of the cost of acquisition is the size of this change.

\begin{definition}[Cost of acquisition]\label{c5:learning-cost}
Suppose that a set of functions of the instance that must be preserved and a new requirement on the instance are given. The \emph{cost of acquisition} of the requirement is the smallest square of the norm $\|d\|^2$ of a change $d$ of the independent parameters under which the requirement is fulfilled and the functions to be preserved do not change. Fulfillment and preservation are understood in the sense stated in the proposition: to first order (Proposition~\ref{c5:alg-C7}) or exactly (Proposition~\ref{c5:rr-C}). The norm is taken in a fixed Euclidean metric of the independent parameters, and comparisons of costs refer to this metric. If there is no such change, the cost of acquisition is infinite.
\end{definition}

Several functional actions that must be acquired while the previous functions are preserved use the same parameters. The following proposition shows how many independent requirements can be fulfilled jointly and what the smallest cost of their joint acquisition is.

\begin{proposition}[Joint resource of functional actions]\label{c5:alg-C7}
We put
\begin{align*}
 E&=\ker DH_{\rm old} &&\text{--- the changes that preserve the previous functions},\\
 J_a&=DQ_a|_E &&\text{--- the derivative of the response $Q_a$ on $E$},\\
 J&=(J_a)_a &&\text{--- the joint map},\\
 E_a&=\operatorname{im}J_a^* &&\text{--- the directions in $E$ to which $Q_a$ responds}.
\end{align*}
Here
\begin{itemize}
\item $H_{\rm old}$~--- the declared actual functions of the instance that must be preserved;
\item $E$~--- the space of changes of the independent
parameters that preserve these functions to first order;
\item $Q_a$~--- the joint response of the action $a$, that is, the function of the parameters that must be changed;
\item $J_a$~--- the restriction of its derivative to $E$, and $J_a^*$~--- the adjoint map.
\end{itemize}
All derivatives are taken with respect to the common independent parameters, taking into account all actual uses, including the formation of representations and the work of the operations that read them.
Then the following statements hold.
\begin{enumerate}
\item The rank of the joint map equals the dimension of the sum of the subspaces $E_a$:
\begin{equation}\label{c5:alg-rank}
 \operatorname{rank}J=\dim\sum_a E_a\leq\dim E.
\end{equation}
\item For $v\in\operatorname{im}J$ the minimal quadratic
cost of a joint correction, that is, the cost of acquisition of the requirement $Jd=v$ (Definition~\ref{c5:learning-cost}), equals
\begin{equation}\label{c5:alg-C8}
 \min_{Jd=v,\ d\in E}\|d\|^2
 =\langle v,(JJ^*)^+v\rangle,\qquad
 d_{\min}=J^*(JJ^*)^+v .
\end{equation}
\item If the requirement is unattainable, that is, for $v\notin\operatorname{im}J$, the cost is infinite.
\end{enumerate}
\end{proposition}
\begin{proof}
The proof is given in Appendix~\ref{c5:alg-resource-proof}.
\end{proof}

For two actions, in item~1 the dimension of the intersection is subtracted from the sum of the dimensions; for an arbitrary
family the usual inclusion--exclusion formula for sets
is not applicable.

\begin{remark}[Consistent and independent requirements]
If $J_a=L_aJ_0$ and the stacked map $L=(L_a)_a$ is injective on $\operatorname{im}J_0$,
the consistent requirements $v_a=L_av_0$ are equivalent to the single requirement $J_0d=v_0$.
Their rank and price equal the rank and price of one common correction, whereas
$k$ independent copies of the same requirement with the same metric and the same $J_0$ require a $k$-fold larger quadratic price.
This is a statement about compatible requirements, and not about every repetition.
\end{remark}

For orthogonal projectors $P_a$ onto $E_a$ the quantity
$\operatorname{tr}(P_aP_b)=\|P_aP_b\|_F^2$ characterizes the geometric
commonality, but not the sign of usefulness. An actual release of the resource
requires preservation of the functions along an admissible path in the parameter space; the tangent kernel
at a single point does not guarantee it.

If, after part of the resource has been released, the space of admissible changes of the parameters expands, the remaining problem can only gain. The following proposition specifies what exactly does not deteriorate and by how much the possible decrease of the risk grows.

\begin{proposition}[Enlargement of the available resource]\label{c5:rr-A}
Let $A$~--- a fixed Jacobian of the remaining problem, and let $E_0\subseteq E_1$~--- nested
admissible spaces of changes of the parameters with orthogonal projectors $P_i$ onto $E_i$. Then the following statements hold.
\begin{enumerate}
\item $AP_1A^*-AP_0A^*=A(P_1-P_0)A^*\succeq0$.
\item The cost of a correction attainable before does not increase.
\item For a residual $z$
the square of the maximal linear decrease on the unit ball increases
by $\|(P_1-P_0)A^*z\|^2$.
\end{enumerate}
\end{proposition}
\begin{proof}
We use the inclusion of the admissible sets and the orthogonal
decomposition $P_1=P_0+(P_1-P_0)$.

\textit{Item~1.} For $E_0\subseteq E_1$ the difference $P_1-P_0$ is an orthogonal projector, and therefore $A(P_1-P_0)A^*$ is positive semidefinite.

\textit{Item~2.} Every correction admissible in $E_0$ is also admissible in $E_1$, and therefore the smallest cost does not increase.

\textit{Item~3.} The maximum of the linear decrease on the unit ball of the space $E_i$ equals $\|P_iA^*z\|$, and by the orthogonal decomposition $\|P_1A^*z\|^2=\|P_0A^*z\|^2+\|(P_1-P_0)A^*z\|^2$.
\end{proof}
A strict advantage arises only given an accessible nonzero signal
of another problem, and not from the nominal number of released parameters.

Next we compare the training that the language itself drives with computations modified by an intervention. To distinguish them, we introduce the word ``natural''.

\begin{definition}[Natural quantities and natural training]\label{c5:natural}
Natural inputs, states and answers are defined in Definition~\ref{c4:r-realizations}. A quantity is called \emph{natural} if it is computed by the actual instance on the prefixes of the language without interventions (Definition~\ref{ltint:p00:f11}), and its averages are taken with the weights that the language specifies. In particular, natural logits, states and tables refer to the actual computation on the texts of the language.

\emph{NLL} (the negative log-likelihood) is the risk $R$ of Definition~\ref{c5:s4-1-2}; the natural NLL~--- this risk with the weights of the language.

\emph{Natural training} is gradient descent or gradient flow on the risk $R$ without additional penalties and interventions.

The catalog and the natural catalog are defined in Definition~\ref{c4:r-realizations}. In this chapter the rows of the catalog~--- input histories, that is, prefixes or pairs of a prefix and a context, and the weights of the natural catalog are specified by the language.
\end{definition}

One step of natural training changes the risk of all parts of the language at once. If the risk is decomposed into parts, one can see how a step caused by one part changes the risk of another. For this purpose the terms of the risk are divided into fixed groups, called \emph{strata}, so that each term enters exactly one stratum (without double counting).

\begin{proposition}[Competition in natural training]\label{c5:alg-C9}
We decompose the same NLL as $R=\sum_a R_a$ over fixed strata
without double counting. We put
\begin{align*}
 g_a&=\nabla R_a &&\text{--- the gradient of the stratum $a$},\\
 g&=\sum_a g_a &&\text{--- the full gradient},\\
 \theta^+&=\theta-\eta g &&\text{--- the descent step with step size $\eta>0$}.
\end{align*}
\begin{enumerate}
\item If $\nabla R_a$ has a Lipschitz
constant $M_a$ on the segment of the step, then
\begin{equation}
 |R_a(\theta^+)-R_a(\theta)+\eta\sum_b\langle g_a,g_b\rangle|
 \leq \tfrac12 M_a\eta^2\|g\|^2 .
\end{equation}
\item In the flow the derivative of $R_a$ equals $-\sum_b\langle g_a,g_b\rangle$.
\end{enumerate}
\end{proposition}
\begin{proof}
\textit{Item~1} is Taylor's formula along the actual full step: the linear term equals $-\eta\langle g_a,g\rangle=-\eta\sum_b\langle g_a,g_b\rangle$, and the remainder is estimated by the Lipschitz property of $\nabla R_a$.

\textit{Item~2.} Along the flow $\dot\theta=-g$ the derivative of $R_a$ equals $\langle g_a,-g\rangle$.
\end{proof}

For weighted
natural logits $g_a=J_a^*z_a$, where $J_a$~--- the full Jacobian of the weighted natural logits of the stratum $a$, and $z_a$~--- its weighted probability residual. Then
the interaction equals $\langle z_a,J_aJ_b^*z_b\rangle$.
The off-diagonal entries of the Gram matrix may have either sign. This current tangent structure is related to the NTK~\cite[Sect.~4]{ltint-alg-jacot2018}; neither the infinite-width limit nor constancy of the kernel is assumed here. A negative scalar product of gradients is known as task conflict~\cite[Sect.~1]{ltint-alg-yu2020}. In contrast to gradient-modification methods, what is studied here is the ordinary step of a single natural NLL.

For identical gradients a common correction fulfills identical
requirements at the price of one copy; for opposite gradients
a joint strict decrease may be impossible. At a stationary
point individual nonzero gradients may compensate one another.
This is not a criterion of local minimality and not a requirement to eliminate
alternative implementations at every local minimum.

\subsection{What Part of the Signal Is Available to an Element}
\label{c5:element}

The derivative of a multilayer computation is given by Theorem~\ref{ltint:p00:f08}, and for parameters shared by several heads and positions Theorem~\ref{ltint:p00:src:a04:thm:sharing} is applied, with the full differential of attention from Theorem~\ref{ltint:p00:f10}. Here we establish the conditions for the formation and use of a semantic unit, which do not follow by themselves from the general rule of differentiation.

The gradient with respect to the state is defined for each position. An element with shared
parameters has one gradient for all positions. We show which terms it
must sum even before a specific feature is chosen.

First, an element on the complete live boundary and its switching off are introduced (Definitions~\ref{c5:s4-5-6} and~\ref{c5:x1-off}); then the gradient with respect to the parameters of the element is computed (Lemma~\ref{c5:gradient}). Definition~\ref{c5:x1-sees} states when a switched-off element sees undertraining; Lemma~\ref{c5:a} and Corollary~\ref{c5:g-cor} show that descent switches such an element on. The definition of trainability~\ref{c5:working} and Lemma~\ref{c5:b-a} give the visibility criterion. Corollaries~\ref{c5:n1} and~\ref{c5:n4}, under a deficit (Definition~\ref{c5:s4-7}), rule out a switched-off trainable element at a global and at a local minimum.

A component of the computation of a transformer, for example a channel of a fully connected layer or an attention head, contributes a term to the state on the complete live boundary: the output matrix multiplies a feature computed from the input of this component. We call a component of this kind with its own independent parameters an element.

\begin{definition}[Element on the boundary]\label{c5:s4-5-6}
Let $\zeta$ be a complete live boundary. We call an \emph{element} $e$ a component of the computation (Section~\ref{ltint:p00:mechanisms}) with independent parameters
$(A_e,\omega_e)$ for which
\begin{align*}
 \Theta&=\Theta_{-e}\times\mathbb R^{d_\zeta\times k_e}\times\Omega_e &&\text{--- separation of the parameters},\\
 y_\zeta(\xi;\theta)&=b_\zeta(\xi;\vartheta)
        +A_e a_e(\omega_e;u_e(\xi;\vartheta)) &&\text{--- contribution of the element to the state}.
\end{align*}
Here
\begin{itemize}
\item $\vartheta\in\Theta_{-e}$~--- all the remaining parameters;
\item $b_\zeta$~--- the contribution of the remaining paths;
\item $u_e$~--- the input of the element;
\item $a_e\in\mathbb R^{k_e}$~--- its feature, and $k_e$~--- the number of coordinates of the feature;
\item $A_e$~--- the output matrix;
\item $\omega_e$~--- a setting from the open set $\Omega_e$.
\end{itemize}
The input, $b_\zeta$, the continuation and the readout depend only
on $\vartheta$. The feature is continuously differentiable with respect to the setting.
\end{definition}

\begin{example}
A channel of a fully connected layer with its own output column is an element: the feature $a_e$ is scalar ($k_e=1$) and equals the value of the nonlinearity of the channel at the input $u_e$, the setting $\omega_e$ consists of the input weights of the channel, and $A_e$~--- the output column. An attention head with a free output matrix is also an element: the feature~--- the output of the head before the output projection, the input~--- the states of the positions that the head reads, the setting~--- the query, key and value matrices, and $A_e$~--- the output projection.
\end{example}

When parameters are tied, all their uses
must be taken into account. Below $\dot a_e$ denotes the matrix of the derivative of the feature
with respect to $\omega_e$. We abbreviate the arguments of the feature in the current configuration to $\xi$, for example $a_e(\xi)=a_e(\omega_e;u_e(\xi;\vartheta))$.

An element may contribute nothing to the computation if its output matrix is zero, or it may make a contribution that does not affect the predictions. A group of elements is redundant for given predictions if the same predictions are attainable without it.

\begin{definition}[Switched-off element and redundant group]\label{c5:x1-off}
An element is \emph{switched off} if $A_e=0$, and \emph{unused} if
switching it off preserves the predictions on $\Xi$. A group of elements is \emph{redundant}
for the given predictions if in the same profile they are realized with the group
switched off, possibly with other values of the remaining parameters.
\end{definition}

The gradient with respect to the parameters of an element collects the sensitivities of all positions. Positions with the same input of the element give the same feature, and therefore their sensitivities are summed before being multiplied by the feature.

\begin{lemma}[Gradient with respect to an element]\label{c5:gradient}
Let $U_e$ be the set of attained inputs, that is, of the values $u_e(\xi)$ for $\xi\in\Xi$. Denote
\[
 G_e(u)=\sum_{\xi:u_e(\xi)=u}\delta_\zeta(\xi)
\]
the total sensitivity of the prefixes with input $u\in U_e$.
Then
\begin{align}
 \nabla_{A_e}R
 &=\sum_\xi\delta_\zeta(\xi)a_e(\xi)^\top
   =\sum_{u\in U_e}G_e(u)a_e(\omega_e;u)^\top,\label{c5:g-4-4}\\
 \nabla_{\omega_e}R
 &=\sum_\xi\dot a_e(\xi)^\top A_e^\top\delta_\zeta(\xi)
   =\sum_{u\in U_e}\dot a_e(\omega_e;u)^\top A_e^\top G_e(u).
 \label{c5:g-4-5}
\end{align}
\end{lemma}
\begin{proof}
For fixed $\vartheta$ the variation of the state equals
$dA_e\,a_e+A_e\dot a_e\,d\omega_e$. We substitute it into
$dR=\sum_\xi\langle\delta_\zeta(\xi),dy_\zeta(\xi)\rangle$.
Extracting the coefficients and grouping by $u$ give both equalities.
\end{proof}

For $A_e=0$ one can change the setting $\omega_e$ without changing the state or the risk. Therefore one can ask what gradient with respect to the output matrix would be obtained under another setting of the switched-off element.

\begin{definition}[Visibility of undertraining]\label{c5:x1-sees}
Let the element $e$ be switched off. For a setting $\omega\in\Omega_e$ denote
\[
 M_e(\omega)=\sum_\xi\delta_\zeta(\xi)a_e(\omega;u_e(\xi))^\top
\]
the gradient with respect to the output matrix after the setting is replaced by $\omega$.
We say that the element \emph{sees undertraining} if this
matrix is nonzero for at least one setting.
\end{definition}

If a switched-off element sees undertraining, it can be switched on in the direction opposite to the matrix $M_e$, and the risk decreases at a nonzero rate.

\begin{lemma}[First variation of a switched-off element]\label{c5:a}
Let $M=M_e(\omega)\ne0$. Consider the path $\theta_t$ with the setting $\omega$,
$A_e(t)=-tM/\|M\|_F$ and the remaining parameters unchanged. The derivative of the risk along the path at zero equals $-\|M\|_F$.
If the derivative along the path is $\Lambda$-Lipschitz on $[0,t]$, then
\[
 R(\theta_t)\le R(\theta_0)-t\|M\|_F+\Lambda t^2/2.
\]
\end{lemma}
\begin{proof}
When the element is switched off, a change of the setting preserves both the table and its
sensitivities. The scalar product of the gradient matrix with the direction of the
path equals $-\|M\|_F$. We integrate the upper bound on the derivative.
\end{proof}

If the matrix $M_e$ is nonzero already at the current setting, switching on occurs in one ordinary step of gradient descent.

\begin{corollary}[Switching on in one step]\label{c5:g-cor}
If $M_e(\omega_e)\ne0$ already at the current setting of the switched-off element,
one step of gradient descent with step size $\eta>0$ sends its matrix
to $-\eta M_e(\omega_e)$. If on the segment of the step the gradient of the risk is
$L$-Lipschitz and $\eta L\le1$, the risk decreases by at least
$\eta\|M_e(\omega_e)\|_F^2/2$.
\end{corollary}
\begin{proof}
We use~\eqref{c5:g-4-4}. Integration of the derivative along the full
step gives a gain of at least $\eta(1-\eta L/2)\|\nabla R\|^2$.
The squared norm of the gradient includes the squared norm of the indicated matrix.
\end{proof}

The existence of a suitable setting and a nonzero gradient at the current
setting have different consequences. For the first question three conditions are needed: the features of the element must be sufficiently rich, different prefixes must give the element different inputs, and the undertraining of the final state must reach the boundary.

\begin{definition}[Trainability]\label{c5:working}
An element is \emph{trainable} when switched off in a given configuration
if the following conditions hold.
\begin{enumerate}
\item The tables of individual coordinates $a_{e,l}(\omega;u)$ over $u\in U_e$
for all $\omega,l$ linearly span $\mathbb R^{U_e}$.
\item Distinct prefixes from $\Xi$ give distinct inputs $u_e$.
\item For each $\xi$ with $g(\xi)\ne0$ we have
$(D_{y(\xi)}\Phi_{\zeta,\xi})^\top g(\xi)\ne0$.
\end{enumerate}
Here $a_{e,l}$~--- the coordinate of the feature with number $l$, and $\mathbb R^{U_e}$~--- the space of real functions on $U_e$.
If the conditions hold at every switching off with risk not above $\bar R$,
we call the element \emph{stably trainable} at this level.
\end{definition}

The first condition admits different settings for different tables.
At the last boundary the third condition holds, since the continuation
to the final state is the identity.

\begin{example}
Let the input of the element be scalar, let $U_e$~--- a finite set of distinct numbers, $k_e=1$, $\Omega_e=\mathbb R$ and $a_e(\omega;u)=e^{\omega u}$. For $\omega=0,1,\ldots,|U_e|-1$ the tables $(e^{\omega u})_{u\in U_e}$ form the rows of a Vandermonde matrix over the distinct numbers $e^u$, and therefore they span $\mathbb R^{U_e}$, and the first condition holds. A feature that does not depend on the input does not satisfy the first condition if $U_e$ contains at least two inputs.
\end{example}

The following lemma reduces the question of whether an element sees undertraining to a question about the sensitivities on the boundary and, finally, about the undertraining vectors.

\begin{lemma}[Visibility criterion]\label{c5:b-a}
The following statements hold.
\begin{enumerate}
\item Under the first condition of trainability, $M_e\equiv0$ is equivalent to
$G_e(u)=0$ for all $u\in U_e$.
\item\label{c5:b-b} Under the second condition the equalities $G_e=0$ and
$\delta_\zeta=0$ are equivalent.
\item\label{c5:b-c} Under the third condition the equalities $\delta_\zeta=0$
and $g=0$ are equivalent.
\end{enumerate}
\end{lemma}
\begin{proof}
\textit{Item~1.} In~\eqref{c5:g-4-4} each coordinate of $G_e$ is orthogonal to all
spanning tables if and only if it is identically zero.

\textit{Item~2.} For an injective input each sum $G_e$ consists of a single vector.

\textit{Item~3.} If $g$ is nonzero somewhere, we choose such a prefix
of maximal length. In~\eqref{c5:chain} only its own
contribution remains for it, which is nonzero by the third condition. The converse implication
follows from the same formula.
\end{proof}

If, at some level of the risk, every configuration retains a prefix whose prediction can be improved, then no such configuration completes the training. This condition is called a deficit.

\begin{definition}[Deficit at the risk level]\label{c5:s4-7}
For $\bar R\ge R_\Pi^*$ the condition of \emph{deficit} means that every
configuration with $R(\theta)\le\bar R$ has at least one undertrained prefix (Definition~\ref{c5:undertrained}).
\end{definition}

The visibility criterion and the lemma on the first variation imply that, under a deficit, a switched-off trainable element can always improve the risk.

\begin{corollary}[Redundant group]\label{c5:n1}
The following statements hold.
\begin{enumerate}
\item Under a deficit in the region $R(\theta)\le\bar R$, a switched-off trainable element
admits a decrease of the risk by changing only its parameters.
\item\label{c5:n2} If the minimum is global, the deficit condition holds at its level of the risk, and the group is redundant for its predictions, then in the realization with the group switched off none of its elements
possesses trainability.
\item\label{c5:n3} If for some setting of the switched-off element
$\|M_e(\omega)\|_F\ge c_M>0$, and the derivative along the path of
Lemma~\ref{c5:a} is $\Lambda$-Lipschitz up to $c_M/\Lambda$,
where $\Lambda>0$, then $R(\theta)-R_\Pi^*\ge c_M^2/(2\Lambda)$.
This bound does not require a deficit.
\end{enumerate}
\end{corollary}
\begin{proof}
\textit{Item~1.} By Lemma~\ref{c5:b-a} there exists a setting with a nonzero matrix.
We apply Lemma~\ref{c5:a}.

\textit{Item~2.} For a realization of the same predictions the gain from item~1
would contradict global minimality.

\textit{Item~3.} The numerical bound is obtained from Lemma~\ref{c5:a}
at $t=c_M/\Lambda$.
\end{proof}

For a local minimum it is necessary that an improvement occur arbitrarily
close to the initial parameters. The relation of inactive neurons to flat
directions under network embedding is studied in~\cite[Sect.~3]{c5-fukumizu}.
Here analyticity is sufficient for passing to nearby settings.

\begin{corollary}[Local minimum]\label{c5:n4}
Let $\theta_*$ be a local minimum, and let the deficit condition hold for
$\bar R\ge R(\theta_*)$. If $\Omega_e$ is connected and the feature is real
analytic in the setting on each attained input, then at this point
there is no switched-off trainable element $e$.
\end{corollary}
\begin{proof}
Suppose the contrary. By Lemma~\ref{c5:b-a}, $M_e$ has a coordinate
that is not identically zero. The set of its zeros has empty interior
\cite[Proposition~0]{c5-mityagin}. We choose $\omega_n\to\omega_e$ with
$M_e(\omega_n)\ne0$. When the element is switched off, the risk remains the same. For each
setting Lemma~\ref{c5:a} gives an improving step of length less than $1/n$.
The resulting parameters tend to $\theta_*$, which contradicts local
minimality.
\end{proof}

\subsection{Gradient Contribution and the Value of the Lower Unit}
\label{c5:force}

We fix the content independently of the model. This will allow us to isolate
in the gradient the part that changes together with the value of the unit.

First, the value of the lower unit is defined from the language (Definition~\ref{c5:target}); then the labeled sample, the reader of the unit with the formed value, and the gradient contributions are introduced (Definitions~\ref{c5:zone}, \ref{c5:reader} and~\ref{c5:x1-contrib}). Theorem~\ref{c5:force-thm} decomposes the gradient contribution of an element and describes the balance of contributions at a minimum; Corollary~\ref{c5:s5-4} and Remarks~\ref{c5:s5-5} and~\ref{c5:saddle} specify what follows from the balance and what does not. Then the two-factor interface is introduced (Definition~\ref{c5:two-factor}), and Propositions~\ref{c5:x1-width} and~\ref{c5:rr-C} compare the cost of connecting to a ready-made value with the cost of a new formation. The end of the subsection (Proposition~\ref{c5:x1-force-quant}, Theorem~\ref{c5:rr-H}, Propositions~\ref{c5:x1-alt} and~\ref{c5:alg-E5}, and Theorem~\ref{c5:alg-E8}) gives quantitative estimates for the acquisition of a labeled sample and for the elimination of variability within a class.

A lower pattern enters several upper patterns. The value of the lower unit is determined from the language: two manifestations of the lower pattern have the same value if all the chosen upper uses continue after them in the same way.

\begin{definition}[The lower unit and its uses]\label{c5:target}
Let $X\subset\Xi$ consist of prefixes ending with a manifestation
of the lower pattern (Definitions~\ref{p01:d02} and~\ref{p01:ya3}). None of them serves as a proper prefix of another.
For each of $K\ge1$ upper patterns, a finite set
of admissible continuations $C_i$ and an observation $F_{*,i}(x,c)$ of the law of the language
after $xc$ are given, that is, a given function of the continuation law of the prefix $xc$ (Definition~\ref{p01:d18}). It is required that $xc\in\Xi$ for all $x\in X$ and $c\in C_i$.
We introduce the \emph{value of the lower unit} $S(x)$ by the rule
\[
 S(x)=S(x')\quad\Longleftrightarrow\quad
 F_{*,i}(x,c)=F_{*,i}(x',c)
 \quad\text{for all }i,\ c\in C_i .
\]
Then $F_{*,i}(x,c)=f_i(S(x),c)$ on the attained pairs. We denote
\begin{align*}
 \mu(x)&=P(x)\Big/\sum_{x'\in X}P(x') &&\text{--- the normalized mass of the manifestation},\\
 S_0&=S(X),\qquad \pi_s=\mu\{x:S(x)=s\} &&\text{--- the values and their masses}.
\end{align*}
Here
\begin{itemize}
\item $i=1,\ldots,K$~--- the number of the upper pattern, that is, of the upper use of the lower unit;
\item $f_i$~--- the function on pairs (value, continuation) through which the observation is expressed;
\item $S_0$~--- the set of values of the lower unit;
\item $\pi_s$~--- the mass of the value $s\in S_0$.
\end{itemize}
\end{definition}

For a fixed type, the value $S(x)$ is given by that part of the contextual
signature from Chapter~\ref{sec:p01}%
\ifcsname r@p01:d16\endcsname
\ (Definition~\ref{p01:d16})%
\fi
which corresponds to the chosen upper uses.
If these observations distinguish all classes of content, then $S(x)$ uniquely
determines the value of the semantic unit, and otherwise several classes may correspond to one
value $S(x)$.

\begin{example}
Let the whole law of the next symbol serve as the observation. Then $S(x)=S(x')$ means that after $xc$ and after $x'c$ the next symbol has one and the same law for all $i$ and all $c\in C_i$.
\end{example}

Under incomplete
observation, two different hidden parses may have the same value.
If the continuations depend on joint roles, their joint law is preserved
in the observation. The number $K$ characterizes the diversity of the upper uses.
At two levels of the hierarchy, when all upper refinements of positive mass
are enumerated, it coincides with the embedding multiplicity of the lower unit (Definition~\ref{p01:ya3}).

To compare gradients over classes of values, we choose a set of prefixes and label each of them with a value. The average sensitivities over the classes of the labeling show which part of the training signal depends on the value.

\begin{definition}[Labeled sample]\label{c5:zone}
A \emph{labeled sample} consists of a nonempty set $Z\subseteq\Xi$ and a map
$\sigma$ onto a finite set of values.
We put
\begin{align*}
 P_Z(s)&=\sum_{\xi\in Z:\,\sigma(\xi)=s}P(\xi) &&\text{--- the mass of the class $s$},\\
 P(Z)&=\sum_s P_Z(s),\qquad \pi_Z(s)=P_Z(s)/P(Z) &&\text{--- the sample mass and the class share},\\
 d(\xi)&=\delta_\zeta(\xi)/P(\xi) &&\text{--- the sensitivity per repetition},\\
 D(s)&=\mathbb E_Z[d\mid\sigma=s],\qquad \bar D=\mathbb E_Z d &&\text{--- the class and sample averages},\\
 G_\sigma(s)&=\sum_{\xi\in Z:\,\sigma(\xi)=s}\delta_\zeta(\xi)=P_Z(s)D(s) &&\text{--- the total sensitivity of the class}.
\end{align*}
Here $\mathbb E_Z$ is the average with weights $P(\xi)/P(Z)$, and $d$ is
the sensitivity per repetition. We call $D(\sigma)-\bar D$
the \emph{part of the signal depending on the value}.
\end{definition}

\begin{example}
On the set $X$ of Definition~\ref{c5:target} we take $\sigma=S$,
and on the prefixes $xc$ of one family one may take $S(x)$ or the pair $(S(x),c)$.
\end{example}

An element whose feature on the labeled sample depends only on the label uses a ready-made value and does not distinguish prefixes of one class. Such an element is called a reader of the unit.

\begin{definition}[Reader and the formed value]\label{c5:reader}
A reader of a representation is understood in the sense of Definition~\ref{p03a:d4}: it is an actual operator or element whose argument is this representation.
An element \emph{reads the unit} on $Z$ if
$a_e(\xi)=\alpha_e(\sigma(\xi))$ on $Z$, where $\alpha_e$~--- a function on the set of values; such an element is called a reader of the unit. A value is \emph{formed} in this
sense at the boundary if the joint features of its readers distinguish all
values.
\end{definition}

The gradient with respect to the parameters of an element is the sum of the contributions of individual prefixes. Restricting the sum to a labeled sample, we obtain the contribution of this sample to the gradient.

\begin{definition}[Gradient contributions of a labeled sample]\label{c5:x1-contrib}
The \emph{gradient contributions} of a labeled sample to the gradients of the element $e$ with respect to the output matrix and the setting are
\begin{align*}
 F_Z^A(e)&=\sum_{\xi\in Z}\delta_\zeta(\xi)a_e(\xi)^\top,\\
 F_Z^\omega(e)&=\sum_{\xi\in Z}\dot a_e(\xi)^\top A_e^\top\delta_\zeta(\xi).
\end{align*}
\end{definition}

The contribution to the descent step is obtained by multiplying the gradient contribution by $-\eta$. To obtain
the full step, one must add the contribution of $\Xi\setminus Z$. A feature may depend
only on the value at the given point of parameters, although its derivative depends
also on the form of the expression.

The following theorem answers four questions: how the gradient contribution of a reader is assembled from the errors of all upper uses, which part of the contribution of an arbitrary element depends on the value, what happens to the contributions at a local minimum, and whether a switched-off trainable element can remain there.

\begin{theorem}[Gradient contributions and their balance]\label{c5:force-thm}
For an element on the complete live boundary and a labeled sample with value $\sigma$ the
following statements hold.

\begin{enumerate}
\item \emph{Reading a ready-made value.} In any configuration, for a reader
and each level $k$ we have
\begin{equation}\label{c5:s1-5-1-2}
\begin{aligned}
 F_Z^A(e)&=\sum_s G_\sigma(s)\alpha_e(s)^\top,\\
 G_\sigma(s)&=\sum_\tau
 \sum_{\substack{\xi\in Z\\\sigma(\xi)=s}}\ \sum_{\xi'\succeq\xi}
 (D_{y(\xi)}\Phi_{\zeta,\xi'})^\top g^\tau(\xi').
\end{aligned}
\end{equation}
Within each value the residual $d-D(\sigma)$ gives zero contribution.
If also $\dot a_e(\xi)=\dot\alpha_e(\sigma(\xi))$, then
\begin{equation}\label{c5:s1-settings}
 F_Z^\omega(e)=\sum_s\dot\alpha_e(s)^\top A_e^\top G_\sigma(s).
\end{equation}

\item \emph{Decomposition of the gradient contribution.} For an arbitrary element we denote
$\bar a(s)=\mathbb E_Z[a_e\mid\sigma=s]$, $\bar a=\mathbb E_Z a_e$.
Then
\begin{equation}\label{c5:s2-5-3}
\begin{aligned}
 \frac{F_Z^A(e)}{P(Z)}
  &=\bar D\bar a^\top\\
  &\quad+\sum_s\pi_Z(s)(D(s)-\bar D)(\bar a(s)-\bar a)^\top\\
  &\quad+\mathbb E_Z[(d-D(\sigma))(a_e-\bar a(\sigma))^\top].
\end{aligned}
\end{equation}
For a coordinate of the setting with index $j$ the same decomposition holds
for the scalar product of $d$ with $A_e\partial_{\omega_j}a_e$.
In particular,
\begin{enumerate}
\renewcommand{\labelenumii}{\alph{enumii})}
\renewcommand{\theenumii}{\alph{enumii}}
\item\label{c5:s2-a} if $\bar a(s)$ is constant, then the second term
equals zero. For $A_e=0$ the entire gradient contribution to the setting is zero,
\item\label{c5:s2-b} for a reader the third term equals zero,
\item\label{c5:s2-v} let on $X$ with $\sigma=S$ the value be a
correlation-immune composition with respect to the role groups $u,v$ (Definition~\ref{p01:ladder-combination}), that is, for any function
$\varphi$
\[
 \mathbb E_\mu[\varphi(S)\mid u]=
 \mathbb E_\mu[\varphi(S)\mid v]=\mathbb E_\mu\varphi(S).
\]
If the input of the element depends only on one of these groups, the part of the signal
$D(S)-\bar D$ gives zero contribution to both derivatives at any setting.
The same holds for a sum of such contributions.
\end{enumerate}

\item \emph{Balance.} At a local minimum $\theta_*$ on an open region
of parameters
\begin{equation}\label{c5:s3-5-4}
 F_\Xi^A(e)=0,\qquad F_\Xi^\omega(e)=0 .
\end{equation}
If for each $s$ the class indicator on the labeled sample is representable by the features
of elements of one boundary, then
\begin{equation}\label{c5:s3-5-5}
 \sum_j \langle c_j,a_{e_j}(\xi)\rangle
 ={\bf1}_{\{\xi\in Z,\,\sigma(\xi)=s\}}\quad(\xi\in\Xi)
 \quad\Longrightarrow\quad G_\sigma(s)=0 .
\end{equation}
Here $c_j$ are constant vectors, which may depend on $s$.

\item\label{c5:s4} \emph{Trainability.}
Under a deficit at level $\bar R\ge R(\theta_*)$ and analyticity of the features
on connected regions of settings, no trainable element is switched off.
\end{enumerate}
\end{theorem}

\begin{proof}
\textit{Item~1.} We take $\alpha_e(s)$ out of the sum over the prefixes
with a given value. Inserting~\eqref{c5:chain} and~\eqref{c5:t-4-7},
we obtain~\eqref{c5:s1-5-1-2}. If the derivative of the feature is constant within
each class, \eqref{c5:g-4-5} admits the same grouping.

\textit{Item~2.} In the average $\mathbb E_Z[d a_e^\top]$ we decompose both
factors into the conditional average and the deviation from it. The mixed terms
vanish after conditional averaging. We decompose the conditional averages
once more, now relative to $\bar D$ and $\bar a$. This is the law of total
covariance applied coordinatewise. For the settings we apply the same computation
to each pair of corresponding coordinates and add the results.

In the special case~\ref{c5:s2-a}, $\bar a(s)-\bar a=0$; in the special case~\ref{c5:s2-b},
$a_e-\bar a(\sigma)=0$. In the special case~\ref{c5:s2-v} the conditional average $D(S)-\bar D$
for a given $u$ equals zero. The feature and the derivative with respect to the setting are
functions of $u$, so after multiplying by them and averaging, both sums
vanish. For $v$ the argument is identical. Without the condition of correlation immunity,
for a given $u$ there remains $\mathbb E_\mu[D(S)\mid u]-\bar D$.

\textit{Item~3} follows from stationarity with respect to the independent parameters.
We multiply the equality $F_\Xi^A(e_j)=0$ on the right by $c_j$ and add over $j$.
On the left there remains the sum of sensitivities over the required class. For this
the representation of the indicator must hold also outside the labeled sample, where it equals zero.

\textit{Item~4} is a consequence of Corollary~\ref{c5:n4}.
\end{proof}

We specify when the balance implies coincidence of the mean predictions. Here
the same moment equalities arise as in the estimation of
maximum-entropy models \cite[Sect.~3.2]{c5-berger}.

\begin{corollary}[Mean prediction by value]\label{c5:s5-4}
At the last boundary with linear logits
\[
 G_\sigma(s)=P_Z(s)W^\top\big(\bar q_\theta(s)-\bar p(s)\big).
\]
Here $\bar q_\theta(s)$ and $\bar p(s)$~--- the averages of the prediction $q_\theta(\xi)$ and of the law of the language $p_\xi$ over the prefixes of the class $s$ with weights $P(\xi)/P_Z(s)$.
If $W,b$ are free and not tied to other parameters, and the class indicator
on the whole of $\Xi$ is affinely expressible through $h_{\theta_*}(\xi)$, then at a local
minimum $\bar q_{\theta_*}(s)=\bar p(s)$.
\end{corollary}
\begin{proof}
The first formula follows from Corollary~\ref{c5:t-softmax}.
We multiply the equality $\nabla_W R=0$ by the vector of the linear part of the indicator
and add $\nabla_b R=0$ multiplied by its constant term. We obtain
$P_Z(s)(\bar q_{\theta_*}(s)-\bar p(s))=0$. The mass of the class is positive.
\end{proof}

\begin{remark}[Nested patterns]\label{c5:s5-5}
If the whole law of the next symbol is observed, and on the upper labeled sample the class
$(S(x),c)$ is chosen, then under the conditions of the corollary the mean prediction equals
$f_i(S(x),c)$. The zero of $G_\sigma(s)$ alone guarantees the coincidence
after $W^\top$ is applied. Formula~\eqref{c5:s1-5-1-2} explains
why a ready-made value may take part in training on many
upper patterns at once. An increase of their number adds terms and does not guarantee
growth of the norm of the sum. The possibility of recognizing the value anew from its parts
is preserved also at the point of balance.
\end{remark}

\begin{remark}[Why balance is not sufficient]\label{c5:saddle}
We take equiprobable prefixes $x=\pm1$, put
$p(1\mid x)=1/2+x/4$ and set the logits $(wh+b,0)$ with $h=d+A\omega x$.
At the point $w=1$, $d=A=\omega=b=0$ the mean prediction is correct and all five
derivatives are zero. For one class the indicator is given by a constant.
However, for $A=\omega=t$ and the same remaining parameters the change of the risk equals
\[
 \ln\frac{1+\exp(t^2)}{2}-\frac34t^2=-\frac14t^2+O(t^4).
\]
Consequently, there are points of smaller risk arbitrarily close.
\end{remark}

The reading of a representation is often organized as a product of two matrices: a producer writes the features of the inputs into intermediate coordinates, and a reader converts these coordinates into readings. The number of intermediate coordinates bounds the number of independent directions that pass through such a connection. Below we compare the cost of connecting a new reader to a ready-made value with the cost of forming the value anew.

\begin{definition}[Two-factor interface]\label{c5:two-factor}
Let $X$~--- a fixed table of inputs whose columns correspond to the inputs. A \emph{two-factor interface} of width $m$ is a representation of the table of readings in the form $T=OVX$, where
\begin{itemize}
\item $V$~--- the \emph{producer}, that is, the generating factor with values in $\mathbb R^m$;
\item $O$~--- the reader (Definition~\ref{p03a:d4}) of this interface, that is, the \emph{reading factor} that converts $\mathbb R^m$ into readings;
\item $m$~--- the \emph{width}, that is, the number of intermediate coordinates.
\end{itemize}
The table of inputs can be included in the producer; then the interface is a product of two factors. A factor is called \emph{independently adjustable} (\emph{independent}) if its entries are independent parameters of the profile that are not tied to other parameters. An intermediate coordinate is called \emph{free} if the generating coordinate (the row of the producer) and the reading coordinate (the column of the reader) corresponding to it are zero. An interface is \emph{actual} if it is realized in the profile and enters the actual computation.
\end{definition}

The width needed for the preserved readings is determined by the rank of their table, and the remaining coordinates can be freed and used to improve the risk.

\begin{proposition}[Width of a two-factor interface]\label{c5:x1-width}
Let an actual independently adjustable two-factor interface
$T=OVX$ of rank $k$ be given, with a fixed table of inputs $X$ and width $m$, and let a rearrangement of its factors be realizable in the same profile and preserve all actual readings. Then the following statements hold.
\begin{enumerate}
\item The same table of all preserved readings is realized with $k$ coordinates, and the remaining $m-k$ coordinates are free.
\item Fewer than $k$ coordinates
are not sufficient.
\item If on a free coordinate a correction $t ab^*$ is allowed, where
$\|a\|=\|b\|=1$, $b$ annihilates the preserved inputs, and
$\langle \nabla_T R,ab^*\rangle<0$, then a small $t>0$ strictly improves the risk.
\end{enumerate}
\end{proposition}
\begin{proof}
\textit{Item~1.} The thin singular value decomposition gives factors with $m-k$ zero
generating and reading coordinates; the construction is given in Appendix~\ref{c5:alg-resource-proof}.

\textit{Item~2.} The rank of a product does not exceed the number of intermediate coordinates.

\textit{Item~3.} A correction on a free coordinate does not change the preserved readings, and its derivative with respect to $t$ at zero equals $\langle \nabla_T R,ab^*\rangle<0$; the estimate of the gain is given in Appendix~\ref{c5:alg-resource-proof}.
\end{proof}

The statement applies only if the factorization
is realizable in the same profile and preserves all actual readings.
Under a distant rearrangement, item~3 excludes global, but not local,
minimality of the original configuration.

If a feature has already been formed, a new reader only needs to connect to it. If there is no feature, a producer and a reader must be formed simultaneously. The following proposition compares the costs of acquisition (Definition~\ref{c5:learning-cost}) in these two cases.

\begin{proposition}[Acquisition saving for a ready-made representation]\label{c5:rr-C}
Let $t>0$, $\|a\|=\|b\|=1$.
\begin{enumerate}
\item In the presence of an already formed
value $s b^*x$, $s>0$, the connection of
an actually independent zero reader for the change
$t ab^*$ has quadratic cost $t^2/s^2$.
\item For two initially zero factors $C,B$ and the requirement
$CB=t ab^*$ the minimal sum of squared norms of the changes equals $2t$.
\end{enumerate}
Here $a$ and $b$~--- the unit vectors that specify the direction of the required change of the table of readings, $s$~--- the scale of the ready-made feature, and $x$~--- the input.
\end{proposition}
\begin{proof}
\textit{Item~1} is obtained by multiplying the new reader by the ready-made producer.

\textit{Item~2} follows from $\|CB\|_F\leq\|C\|_F\|B\|_F$, and the minimum is attained by
two factors of scale $\sqrt t$.
\end{proof}

Item~2 is a special case of the known
variational formula for the nuclear norm~\cite[Lemma~1]{ltint-alg-srebro2004}.
Here it is applied to the acquisition cost for an already existing feature;
feature-reuse regimes are studied in~\cite{p07-lippl2024}.
For $t<2s^2$ the first acquisition is cheaper in the given metric.
For $G=\nabla_T R$ the gradients with respect to the factors equal $GB^*$ and $C^*G$;
on the ready-made feature the first signal equals $sGb$, and for both zero
factors both signals are zero. For an independent update of the first
factor with step $\eta$ the first-order decrease of the risk for the ready-made
feature equals $\eta s^2\|Gb\|^2$; this is a local estimate of the step.
Shared parameters and other uses
may change this comparison. The small local
price of a correction should not be confused with the integral cost of the whole trajectory.

\begin{remark}[Comparison under a nonzero bypass path]
In the scalar case one can compare both ways given a nonzero
initial bypass path, that is, a computation that does not use the ready-made value. Let the initial contribution of the bypass path equal
$\varepsilon^2$, let both multipliers equal $\varepsilon>0$, and let it be required
to add $t>0$ to this contribution. When the ready-made value is connected,
the bypass path is preserved, and the cost of the correction remains $t^2/s^2$.
When the bypass path is changed, the new multipliers $x,y$ must satisfy
$xy=\varepsilon^2+t$. The minimum of the sum
$(x-\varepsilon)^2+(y-\varepsilon)^2$ is attained at
$x=y=\sqrt{\varepsilon^2+t}$. Indeed, for positive
multipliers the sum of squares increases as a function of $x+y$ on the
admissible ray $x+y\geq2\sqrt{\varepsilon^2+t}$. Replacing both
negative multipliers by positive ones decreases the cost.
Thus, the ready-made reading is cheaper for
$\sqrt{\varepsilon^2+t}+\varepsilon<\sqrt2\,s$. The comparison refers
to one initial function and to the given metric of the independent parameters.
\end{remark}

Theorem~\ref{c5:force-thm} shows that for a reader the gradient is assembled from class averages. The following proposition gives a quantitative form of this conclusion for an arbitrary reading factor: the full gradient is close to the product of the tables of class averages if the within-class spread is small.

\begin{proposition}[Quantitative strengthening of the theorem on gradient contributions]\label{c5:x1-force-quant}
Let the full gradient of an independent reading matrix have the form
$G=\sum_x w_x d_x a_x^*$, including all its uses. For independently
given sufficient classes $s$ we denote
\begin{itemize}
\item $a_s,d_s$~--- the averages of the features $a_x$ and of the sensitivities $d_x$ over the class $s$;
\item $w_s$~--- the total weight of the class $s$;
\item $D=(\sqrt{w_s}d_s)_s$ and $H=(\sqrt{w_s}a_s)_s$~--- the tables of weighted class averages;
\item $v_a,v_d$~--- the within-class variances of the features and of the sensitivities.
\end{itemize}
Then
\begin{equation}\label{c5:rr-F}
 G=DH^*+E,\quad \|E\|_F\leq\sqrt{v_av_d},\quad
 \sigma\|D\|_F\leq\|G\|_F+\sqrt{v_av_d}
\end{equation}
for $\sigma_{\min}(H)\geq\sigma>0$ and full column rank.
In the case of non-full rank, the visible part
$DP_{\operatorname{im}H^*}$ with $\sigma_{\min}^+(H)$ is estimated.
\end{proposition}
\begin{proof}
The equality follows from conditional averaging of the product and
the Cauchy--Schwarz inequality for the residual. The last estimate follows from the inequality $\sigma\|D\|_F\le\|DH^*\|_F$ for full column rank and the triangle inequality.
\end{proof}

Under uniform $\sigma$,
square summability of the full gradient and $\sum_t v_{a,t}v_{d,t}<\infty$
the mean class signal is also square summable.
A zero mean signal does not mean that each answer is correct.

The following theorem relates the excess of the risk on a labeled sample to the norm of the gradient: if the required correction of the logits is attainable by a change of the parameters of bounded size, then a small gradient implies a small excess of the risk.

\begin{theorem}[Accessible acquisition of a natural labeled sample]\label{c5:rr-H}
Let $\mathcal L_Z$ be the excess of the natural NLL (Definition~\ref{c5:natural}) on a fixed
labeled sample, with positive target probabilities. We denote by $A$
the full Jacobian of the weighted centered logits and by $d$ the correction
to the target logits on the labeled sample, zero outside it. Under a lower bound
$\mu>0$ of the Hessian of logsumexp we have
$\|d\|^2\leq2\mathcal L_Z/\mu$, $\langle z,d\rangle\leq-\mathcal L_Z$,
where $z$ is the full weighted probabilistic residual.
If $Au=d$ is attainable with $\|u\|\leq\sqrt{K\mathcal L_Z}$, then
\[
 DR[u]\leq-\mathcal L_Z,\qquad
 \|\nabla R\|^2\geq\mathcal L_Z/K .
\]
It suffices that $\sigma_{\min}^+(A)\geq\sigma>0$ on the attainable
direction; then $K=2/(\mu\sigma^2)$.
For an approximate preimage $\|Au-d\|\leq\epsilon\sqrt{\mathcal L_Z}$
we obtain
\[
 \mathcal L_Z\leq2K\|\nabla R\|^2+2\epsilon^2\|z\|^2 .
\]
Here $u$~--- a change of the independent parameters, $K>0$~--- the constant of accessibility of the correction, $\epsilon\ge0$~--- the relative error of the preimage, and $DR[u]$~--- the derivative of the risk in the direction $u$.
\end{theorem}
\begin{proof}
The proof and the criterion of accessibility
are given in Appendix~\ref{c5:alg-learning-proof}.
\end{proof}
The descent is called \emph{sufficient} if each of its steps decreases the risk
by at least half the product of the norm of the gradient and the length of the step:
\[
 R_t-R_{t+1}\geq\tfrac12\|\nabla R(\theta_t)\|\,\|\theta_{t+1}-\theta_t\| .
\]
For ordinary GD this holds when the gradient is Lipschitz along the trajectory
and the step does not exceed the reciprocal of the Lipschitz constant.
Under sufficient descent of ordinary GD with constant step $\eta>0$
and uniform $K$, in the exact case
$\sum_t\mathcal L_{Z,t}\leq 2K(R_0-R_{\inf})/\eta$.
In the approximate case summability of
$\epsilon_t^2\|z_t\|^2$ is also sufficient.
For a nonzero attainable residual risk, the earlier
Theorem~\ref{ltint:p07:asym-60} is applied under its own conditions on the
stationary support, the curvature and the accessible correction.

Instead of attainability of the correction, one may require that the adjoint Jacobian of the labeled sample not contract its residual. Then the excess of the risk on the sample decreases geometrically as long as the interaction with the remaining samples is bounded.

\begin{proposition}[Acquisition under a lower bound on the adjoint Jacobian]\label{c5:x1-alt}
Suppose that, under the alternative condition on the labeled sample, what is required is not an independent
correction but a lower bound $\|A_Z^*v\|\geq\sigma\|v\|$ on the
residual space of the labeled sample. Then the following statements hold.
\begin{enumerate}
\item $\|g_Z\|^2\geq\sigma^2\mu\mathcal L_Z$.
\item If for the remaining labeled samples
$\langle g_Z,g_B\rangle\geq-\rho\|g_Z\|^2-b_t\|g_Z\|$,
$0\leq\rho<1$, then
\begin{equation}\label{c5:rr-N}
 \mathcal L_{Z,t+1}\leq
 (1-\eta(1-\rho)\sigma^2\mu/2)\mathcal L_{Z,t}
 +\frac{\eta b_t^2}{2(1-\rho)}+\frac{M_Z\eta^2}{2}\|g_t\|^2 .
\end{equation}
\end{enumerate}
Here $A_Z$~--- the Jacobian of the weighted centered logits of the labeled sample, $g_Z$ and $g_B$~--- the gradients of the parts of the risk that correspond to the sample $Z$ and to the remaining labeled samples, $g_t$~--- the full gradient at step $t$, $\mathcal L_{Z,t}$~--- the excess of the risk of the sample at step $t$, $M_Z$~--- the Lipschitz constant of the gradient of the part of the risk of the sample $Z$, and $b_t\ge0$~--- the tolerance of the interaction.
\end{proposition}
\begin{proof}
The proof is given in Appendix~\ref{c5:alg-learning-proof}.
\end{proof}

For summable remainders and sufficient descent the labeled sample is acquired even
under a positive global deficit. It suffices, for example, that
$\|A_ZA_B^*z_B\|\leq\sigma b_t$ for $\rho=0$.
Zero interaction of the labeled samples is not required.

Within a class with a common target law, the logits of different prefixes may differ. The following proposition shows that this spread enters the excess of the risk as a separate term and is eliminated by the ordinary NLL if the corresponding correction is accessible.

\begin{proposition}[Elimination of accessible functional variability]\label{c5:alg-E5}
We denote
\begin{itemize}
\item $\ell_x$ --- the natural centered logits of the prefix $x$;
\item $\bar\ell_s$~--- their weighted average in a class with a common target law $p_s$;
\item $v_x=\ell_x-\bar\ell_s$ on the labeled sample and zero outside the labeled sample;
\item $V_\ell=\sum_xw_x\|v_x\|^2$, $\mathbf v=(\sqrt{w_x}v_x)_x$;
\item $L_Z$~--- the excess of the natural NLL on the labeled sample, that is, the quantity $\mathcal L_Z$ of Theorem~\ref{c5:rr-H};
\item $V_N$~--- the natural functional variability of the predictions (Definition~\ref{c4:r-natural-risk}) on the labeled sample;
\item $q_x$~--- the prediction on the prefix $x$, $g$~--- the gradient of the risk, and $z$, $A$ and $u$~--- the same as in Theorem~\ref{c5:rr-H}.
\end{itemize}
Then
\begin{align}
 L_Z&=\sum_s w_sD_{\rm KL}(p_s\|q_s^g)
       +\sum_x w_xD_{\rm KL}(q_{s(x)}^g\|q_x),
       \quad q_s^g=\operatorname{softmax}(\bar\ell_s),\label{c5:rr-G}\\
 \langle z,\mathbf v\rangle&\geq\mu V_\ell,\qquad
 V_N\leq V_\ell,\label{c5:alg-E4}
\end{align}
under a lower bound $\mu>0$ of the Hessian between the average and the actual
logits. If $\|u\|\leq K\sqrt{V_\ell}$,
$\|Au+\mathbf v\|\leq\epsilon\sqrt{V_\ell}$, then
\[
 \sqrt{V_\ell}\leq(K\|g\|+\epsilon\|z\|)/\mu .
\]
\end{proposition}
\begin{proof}
The proof is given in Appendix~\ref{c5:alg-learning-proof}.
\end{proof}
Under exact accessibility and stationarity, $V_\ell=0$ irrespective of the
systematic error of the class; under uniform constants and
summable squares of the remainder, $\sum_t V_{\ell,t}<\infty$.
This is the action of the ordinary NLL, and not of a new regularizer.

If a reader must preserve the class averages and its other uses, part of the within-class spread may turn out to be impossible to eliminate. The following theorem computes this forced remainder.

\begin{theorem}[Forced remainder under preservation of readings]\label{c5:alg-E8}
Let $\ell_x=Wa_x+b$ be an actual independently variable
affine reader with fixed full inputs. We include all
preserved means and other uses in the subspace $M$,
and the columns $X=(\sqrt{w_x}(a_x-\bar a_{s(x)}))_x$ in the table
of within-class differences. We put $P=P_{M^\perp}$,
$K=PX$, $P_K=K^+K$, $X_f=X(I-P_K)$, $\rho=\|WX_f\|_F$.
Then
\[
 \min_{\Delta W|_M=0}\|(W+\Delta W)X\|_F^2=\rho^2,\qquad
 \Delta W_*=-WXK^+P .
\]
Under a lower curvature $\mu$ on the natural segments, an upper one
not exceeding one, and admissibility of this competitor,
\begin{equation}\label{c5:alg-E9}
 \sqrt{V_\ell}\leq
 2\|g_W\|_F\|K^+\|_{\rm op}/\mu+\rho/\sqrt\mu .
\end{equation}
At a local minimum of a free reader,
$\rho^2\leq V_\ell\leq\rho^2/\mu$. In particular, for $\rho=0$ the removable variability vanishes even in the presence of a nonzero systematic error of the class.
\end{theorem}
\begin{proof}
The proof is given in Appendix~\ref{c5:alg-learning-proof}.
\end{proof}
The remainder is determined by the already preserved functions and the geometry of the inputs.
The condition $\operatorname{im}X\cap M=\{0\}$ is sufficient for $\rho=0$,
but not necessary. Under uniform constants and
$\sum_t\rho_t^2<\infty$ the variance is summable along the ordinary trajectory.
This is not a lower bound over all possible rearrangements of the network.
For the same actual reader, the same natural table $X$
and the independently verified mixed contrasts of Theorem~\ref{c4:alg-E11},
substituting \eqref{c5:alg-E9} into \eqref{c4:alg-E11-eq} gives
\[
 \sqrt{B_{\rm act}}\leq\|X^+D\|_{\rm op}
 \left(2\|g_W\|_F\|K^+\|_{\rm op}/\mu+\rho/\sqrt\mu\right)
 +\|W(I-XX^+)D\|_F ,
\]
where $B_{\rm act}$~--- the quantity of Theorem~\ref{c4:alg-E11}, that is, the weighted sum of squared differences of the probabilistic responses on a mixed history and on its natural support.
Thus the quantitative estimate of the mixed response is preserved
also in the presence of a nonzero systematic error, but it does not eliminate the uncovered
remainder without a separate condition.

\subsection{Where a New Distinction Arises}
\label{c5:birth}

In this subsection the parameters of the instance are fixed, and we determine where inside the computation the difference between the classes of the lower unit first appears. First, two differences that are measured on tables of responses are introduced (Definition~\ref{c5:contrasts}), together with the events and ports of the computation (Definition~\ref{c5:events}). Proposition~\ref{c5:t154} points out the first event whose output carries the difference. Then the early boundary with the record of the value (Definition~\ref{c5:s6-1}) and the substitution of the record (Definition~\ref{c5:x2-subst}) are introduced; the tests of Subsections~\ref{c5:measurement}--\ref{c5:budgets} are built on them. At the end of the subsection we consider how training creates new accessible directions in the table of representations (Definition~\ref{c5:x2-availability}, Propositions~\ref{c5:rr-K}--\ref{c5:x2-upstream}).

In training, the frequencies of continuations were determined by the language. To compare the classes of the lower unit with one another, it is more convenient to present to all classes the same contexts with the same weights. Then the difference of the responses is caused by the value of the lower unit, and not by which contexts occur more often after the prefixes of different classes. The difference itself is measured by orthogonal projectors that retain from a table its dependence on the value and its dependence on the context.

\begin{definition}[Two differences]\label{c5:contrasts}
Let the parameters $\theta$ be fixed and let one of the uses of Definition~\ref{c5:target} be chosen; we drop the index $i$ below. Let $n=|S_0|\ge2$, and let every class be presented with the same admissible contexts $c\in C$ with the same positive weights $\nu(c)$ of sum one. A \emph{table} is a function $Z(x,c)$ of a prefix $x\in X$ and a context $c\in C$ with values in a finite-dimensional Euclidean space. We introduce the spaces and orthogonal projectors
\begin{align*}
 U&=\{u(S(x)):\mathbb E_\mu u=0\} &&\text{--- the centered functions of the value},\\
 P_U Z&=\mathbb E[Z\mid S]-\mathbb E Z &&\text{--- the difference of the means over the values},\\
 P_C^0 h&=h-\mathbb E_\nu h &&\text{--- the change under a change of context},\\
 Q&=P_U\otimes P_C^0 &&\text{--- the difference of values that changes with the context}.
\end{align*}
Here
\begin{itemize}
 \item $n$~--- the number of values of the lower unit, $S_0=S(X)$ (Definition~\ref{c5:target});
 \item $C$~--- the set of admissible continuations of the chosen use, called contexts below;
 \item $\nu$~--- a probability on $C$, $\nu(c)>0$;
 \item $U$~--- the space of $\mu$-centered functions of the prefix that depend only on the value $S(x)$;
 \item $P_U$~--- the projector that singles out the difference of the means over the values of the lower unit;
 \item $P_C^0$~--- the projector that singles out the change under a change of context;
 \item $Q$~--- the projector that retains the part of the first difference that changes together with the context.
\end{itemize}
The norms of tables, unless stated otherwise, are root-mean-square with respect to $\mu\otimes\nu$:
\[
 \|Z\|^2=\sum_{x\in X}\sum_{c\in C}\mu(x)\nu(c)\|Z(x,c)\|^2,
\]
where $\|Z(x,c)\|$~--- the Euclidean norm of the value, so that vector coordinates are combined by the rule of the Euclidean norm. For an external target $F_*(x,c)=f(S(x),c)$ and the observation of the model of the same name $Y(x,c)$ we put
\[
 a_*=\|QF_*\|,\qquad \varepsilon=\|Y-F_*\|,\qquad a=\|QY\|.
\]
Here
\begin{itemize}
 \item $F_*$~--- the table of the chosen observation $F_{*,i}$ of the law of the language, $f=f_i$ (Definition~\ref{c5:target});
 \item $Y$~--- the same observation computed from the predictions of the model (Definition~\ref{ltint:p00:f07});
 \item $a_*$~--- the size of the difference of values that changes with the context, in the language;
 \item $\varepsilon$~--- the error of the model in this observation;
 \item $a$~--- the size of the same difference at the output of the model.
\end{itemize}
\end{definition}

The requirement to present the same contexts to every class relies on the admissibility of all pairs $xc$ stated in Definition~\ref{c5:target}. For a language with restricted compatibility a separate check of the carrier is needed.

\begin{example}
Let the target be a sum of a function of the value and a function of the context: $F_*(x,c)=g(S(x))+h(c)$. Then $QF_*=0$: the projector $P_C^0$ annihilates the first term, which does not depend on the context, and $P_U$ annihilates the second, which does not depend on the prefix. Therefore, for $a_*>0$ the target does not decompose into such a sum: the influence of the value of the lower unit on the target depends on the context. For example, for two values $S(x)=\pm1$ with equal masses and two equiprobable contexts $c=\pm1$, the target $F_*(x,c)=S(x)c$ satisfies $QF_*=F_*$, and $a_*=1$.
\end{example}

To indicate the place inside the computation where the difference first appears, the computation of the instance is regarded as a finite sequence of elementary events that exchange messages.

\begin{definition}[Events and ports]\label{c5:events}
We unfold the computation graph of the instance (Definition~\ref{ltint:p00:f01}) along the input positions.
\begin{itemize}
 \item An \emph{event} is a single application of one operation of the computation graph at one position.
 \item A port is understood in the sense of Definition~\ref{p03b:d-probes}: it is a place of the computation graph at which the result of an operator is read off and from which the message (Definition~\ref{p03b:d-homogeneous}) is passed to the following operations. The inputs and outputs of each event are ports.
 \item \emph{Initial ports} are the ports through which the input data enter the computation.
 \item A \emph{group of ports} is a finite set of ports, and the \emph{output group} of an event is the set of its output ports.
 \item A \emph{topological order} is any order of events in which each event comes after all the events whose outputs serve as its inputs. An event $B$ is a \emph{descendant} of an event $A$ if there is a path along message passing from the output group of $A$ to the inputs of $B$.
\end{itemize}
The values of a port on natural data form a table; a port and its table are denoted by one letter. The \emph{projection of a port} onto one of the spaces of Definition~\ref{c5:contrasts} is the projection of its table, and for a group of ports it is the projection of the table of their joint values.
\end{definition}

If there is no difference at the input and there is one at the output, then it arises in some event. The following proposition shows that the first such event must be nonlinear.

\begin{proposition}[First formation]\label{c5:t154}
We choose one of the spaces of differences of Definition~\ref{c5:contrasts}. Let the initial ports have zero projection onto the chosen space of differences, and let the projection of the output be nonzero.
\begin{enumerate}
 \item In a fixed topological order there exists a first event with nonzero projection.
 \item For this event, on the region under consideration, the output is not an affine function of the inputs.
 \item For $Q$, under an affine final reading and a separate feeding of the prefix and the context, that is, when each initial port depends only on $x$ or only on $c$, the condition $\varepsilon<a_*$ is sufficient for the conclusions of items~1 and~2.
\end{enumerate}
\end{proposition}
\begin{proof}
\textit{Items~1 and~2.} We supplement the initial coordinates by a constant. After each event we adjoin its output coordinates to their linear span. As long as the projection of all generators is zero, it is zero on the whole span. The projection of the output is nonzero, and the number of events is finite, so the first event with nonzero projection exists. The first nonzero output adds a new direction even relative to all the preceding coordinates. An affine function of the inputs of the event would lie in the previous span, and therefore the output of this event is not affine.

\textit{Item~3.} In this case $a\ge a_*-\varepsilon>0$ by contractivity of the projector. The separate inputs depend only on $x$ or only on $c$, and therefore their $Q$-projections are zero.
\end{proof}

\begin{example}
Let the prefix carry two independent symbols $u,v$, each equal to $\pm1$ with equal probability, and let the value of the lower unit be their product. The difference $S=uv$ is orthogonal to every function of one symbol, and therefore the initial ports that carry $u$ and $v$ separately have zero projection onto $U$. A port with the coordinate $uv$ expresses this difference linearly for the first time. If such a port is already fed to the input, the statement about the first internal formation loses its basis.
\end{example}

Conversely, the added direction acquires linguistic meaning only through the given observation and its reading. For a single lower contrast, that is, a single function from $U$, it suffices to apply the argument to a subspace $H\subset U$ orthogonal to the initial coordinates. Everywhere below, the projection onto $U$ is needed precisely for conclusions about all classes.

Proposition~\ref{c5:t154} points out the event in which the difference of the values of the lower unit first appears in the subgraph of the prefix, that is, in the part of the computation before the context arrives. Immediately after this event the full state can be decomposed into a shift that depends only on the class and a remainder. The shift plays the role of a record of the value, and the following definitions make it possible to replace one record by another.

\begin{definition}[Early boundary and record of the value]\label{c5:s6-1}
Let $A$ be the first event of the subgraph of the prefix at whose output a nonzero $U$-component arises, that is, a nonzero projection onto $U$ (Proposition~\ref{c5:t154}). The \emph{early boundary} is the complete live boundary $\zeta_A$ (Definition~\ref{ltint:p00:boundary}) immediately after the first formation of a nonzero $U$-component in the subgraph of the prefix, before the context arrives. We require that the $U$-component be located only on the output group of the event $A$. All further uses of the same record are marked consistently, so that the substitution below changes them identically. We also include in the boundary the arguments through which the computation can bypass $A$, that is, its bypass branches. We put
\begin{align*}
 z_0&=\mathbb E Z_A &&\text{--- the mean full state},\\
 j(s)&=\mathbb E[Z_A\mid S=s]-z_0 &&\text{--- the record of the value of the class $s$},\\
 R(x)&=Z_A(x)-z_0-j(S(x)) &&\text{--- the residual of the recipient $x$},\\
 \mathbb E[R\mid S]&=0 &&\text{--- the residual does not change the class means}.
\end{align*}
Here
\begin{itemize}
 \item $Z_A(x)$~--- the full state of the early boundary for the prefix $x$;
 \item $z_0$~--- the mean of this state with respect to $\mu$;
 \item $j(s)$~--- the \emph{record} of the value of the class $s\in S_0$, or the recorded value of the class;
 \item $R(x)$~--- the \emph{residual of the recipient} $x$, that is, the part of the full state not explained by the record.
\end{itemize}
\end{definition}

The record can be replaced by the record of another class or deleted, keeping the residual. This yields an intervention that changes only the value recorded at the early boundary.

\begin{definition}[Substitution and deletion of the record]\label{c5:x2-subst}
In the notation of Definition~\ref{c5:s6-1} we put
\begin{align*}
 T&=S_0\cup\{\varnothing\} &&\text{--- the donor classes and the empty symbol},\\
 j(\varnothing)&=0 &&\text{--- the empty record},\\
 Z^t(x)&=z_0+j(t)+R(x),\qquad t\in T &&\text{--- the state after the substitution}.
\end{align*}
A \emph{recipient} is a prefix $x$ whose residual $R(x)$ is preserved. A \emph{donor} is a prefix whose class record is placed in the position of the recipient's own record; this is a special case of the donor of a substitution (Definition~\ref{c4:r-substitution}) in which what is transferred is not a group of arguments but the record of a class; since the record depends only on the class, the substitution is determined by the \emph{class of the donor} $t\in T$. For $t=S(x)$ we have the \emph{natural row} $Z^{S(x)}(x)=Z_A(x)$, for $t=\varnothing$ the record is \emph{deleted}, and for $t=s$ the record of the class $s$ is \emph{substituted}. The states $Z^t(x)$ with $t\ne S(x)$ are called \emph{mixed}. All variants must belong to the domain of definition of the same operators at the same parameters; this requirement is called the \emph{admissibility} of the substitution.
\end{definition}

\begin{example}
Let two classes $S(x)=\pm1$ have equal masses, and let the full state of the early boundary be $Z_A(x)=(S(x),r(x))\in\mathbb R^2$, where $\mathbb E[r\mid S]=0$. Then $z_0=0$, the record equals $j(s)=(s,0)$, and the residual of the recipient equals $R(x)=(0,r(x))$. The substitution gives $Z^t(x)=(t,r(x))$, and the deletion gives $Z^\varnothing(x)=(0,r(x))$: the first coordinate carries the record, and the second the residual of the recipient.
\end{example}

The notations $S(x)$ and $j(S(x))$ answer different questions. The first
is defined by the language. The second is extracted from the working network and may still
coincide for different $S$.

A comparison with a replacement of the internal value, that is, with an intervention (Definition~\ref{ltint:p00:f11}),
is used in studies of causal abstraction~\cite{c5-geiger,p03b-geiger2025}.
A distributed interchange intervention in a rotated subspace is
defined in~\cite[Definitions~2 and~3]{c5-geiger-das}. There the value
is taken from a single donor. In Definitions~\ref{c5:s6-1} and~\ref{c5:x2-subst} the conditional
mean of the class is substituted, and the residual of the recipient is kept.

The difference between removing information about the input and replacing it with information
characteristic of another input is analyzed for ablations
in~\cite[Sects.~2.1 and~2.3]{c5-li-janson}. It is also shown there that the constant
value minimizing the expected loss gives the smallest increase of
loss among full ablations. For $t=\varnothing$ the substitution zeroes out
the whole record $j(S(x))$. If $R(x)$ depends on the input, then for the full state
$Z_A(x)$ this is a partial ablation, since the residual is kept.

An intervention on a subspace by itself admits a false
identification of the component of the computation that carries the value: a successful substitution may activate a direction that did not take part in the natural answer~\cite[Sect.~3, Appendix~A.3]{c5-makelov}, \cite[Theorem~1]{p03b-sutter2026}. Therefore below both the recipient and the whole set of live arguments are fixed. The experimental detection and connection of operations through verifiable read and write interfaces is considered by Chen et al.~\cite[Sects.~3.2--3.4, 6--7]{g10-chen2026assembly}. At the same time, an external assembly of verified calls does not establish their regular connection within a single natural computation.

\paragraph{Formation and redistribution of accessible directions.}
Difference may become accessible not only in a single event of one computation but also in the course of training: the table of representations changes, and with it changes the space of functions that can be read linearly from it. The following definition measures which part of a given semantic subspace is accessible to linear reading.

\begin{definition}[Accessibility of a semantic subspace]\label{c5:x2-availability}
Let $H$ be a weighted table of actual representations, $E=\operatorname{row}H$, $L=\operatorname{im}H$, $k=\operatorname{rank}H$. For an independently given semantic subspace $S$ in the row space we define the \emph{accessibility}
\[
 a_S=\operatorname{tr}(P_EP_S)=\|P_EP_S\|_F^2 .
\]
Here
\begin{itemize}
 \item $H$~--- the matrix whose columns correspond to the prefixes of the natural catalog (Definition~\ref{c4:r-realizations}) with their weights, and whose rows are the coordinate functions of the representation on these prefixes;
 \item $E$~--- the row space of $H$, that is, the functions of the prefix that are linearly read from the representation;
 \item $L$~--- the column space of $H$;
 \item $k$~--- the rank of $H$;
 \item $S$~--- the subspace of functions of the prefix specified by the law of the language independently of the model (Definition~\ref{p01:d27});
 \item $P_E,P_S$~--- the orthogonal projectors onto $E$ and $S$, and $\|\cdot\|_F$~--- the Frobenius norm.
\end{itemize}
\end{definition}

\begin{remark}[Properties of accessibility]
Since $P_E$ and $P_S$ are orthogonal projectors, the accessibility has the following properties.
\begin{enumerate}
 \item We have $0\leq a_S\leq\min(k,\dim S)$, and the equality $a_S=\dim S$ is equivalent to $S\subseteq E$.
 \item For orthogonal requirements, that is, pairwise orthogonal subspaces $S_i$ that must be accessible, $\sum_i a_{S_i}\leq k$; for a full orthogonal decomposition this is an equality.
 \item Intersecting requirements may use a common resource.
\end{enumerate}
If $k$ independent uses each require $r$ independent directions, their direct sum has size $kr$, whereas a consistent diagonal requirement has size $r$. The rank saving $r(k-1)$ is not a saving in FLOPs, that is, in the number of arithmetic operations.
\end{remark}

Under a small change of the table, its rank may grow. New directions are born from the part of the change that leaves both the column space and the row space of the table.

\begin{proposition}[Emergence of a new direction]\label{c5:rr-K}
Let $H_\delta=H+\delta B+o(\delta)$, $Q_L=I-P_L$, $Q_E=I-P_E$ and $N=Q_LBQ_E$.
\begin{enumerate}
 \item If $s_j>0$ are the nonzero singular values of $N$, then $\sigma_{k+j}(H_\delta)=\delta s_j+o(\delta)$ as $\delta\downarrow0$.
 \item For a step of ordinary gradient descent (GD) of length $\delta$ we have $B=-DH\,A^*z$. Decomposing the residual into a class and a remainder part $z=z_S+z_R$, we obtain $N=N_S+N_R$; if $\sigma_r(N_S)>\|N_R\|_{\rm op}$, at least $r$ new directions arise.
 \item If $Q_EK_0\subseteq\operatorname{row}N_S$, $\sigma_{\min}^+(N_S)\geq s>0$, $\|N_R\|\leq b$, then
 \[
  \sup_{\|v\|=1,\ v\in K_0}
  \operatorname{dist}(v,\operatorname{row}H_\delta)\leq b/s+o(1).
 \]
\end{enumerate}
Here
\begin{itemize}
 \item $B$~--- the direction of change of the table, and $\delta>0$~--- its small scale;
 \item $P_L,P_E$~--- the orthogonal projectors onto the column and row spaces of $H$, and $Q_L,Q_E$~--- the projectors onto their orthogonal complements;
 \item $N$~--- the \emph{normal block} of the change, that is, its part that leaves both spaces;
 \item $\sigma_j(\cdot)$~--- the $j$-th singular value in decreasing order, $\sigma_{\min}^+$~--- the smallest positive singular value, and $\|\cdot\|_{\rm op}$~--- the operator norm;
 \item $DH$~--- the derivative of the table $H$ with respect to the independent parameters, and $A$ and $z$~--- the full Jacobian of the weighted centered logits and the full weighted probabilistic residual of Theorem~\ref{c5:rr-H};
 \item $z_S$~--- the class part of the residual, that is, its projection onto the class functions, $z_R=z-z_S$~--- the remainder part, and $N_S,N_R$~--- the normal blocks corresponding to them;
 \item \emph{new directions} are the singular directions of $H_\delta$ with numbers greater than $k$ and singular values of order $\delta$;
 \item $K_0$~--- the subspace of the row space that is required to be made accessible.
\end{itemize}
\end{proposition}
\begin{proof}
The proof is given in Appendix~\ref{c5:alg-birth-proof}.
\end{proof}

If the rank of the table already equals the number of its rows, no new coordinates arise, but the row space rotates, and the accessibility of some semantic subspaces grows at the expense of others.

\begin{proposition}[Rotation of the row space]\label{c5:x2-rotation}
Let the table $H$ have full row rank $m$, that is, let its rank equal the number of rows $m$, and let $H_\delta=H+\delta B+o(\delta)$. We denote by $E(\delta)$ the row space of $H_\delta$ and by $H^+$ the pseudoinverse matrix.
\begin{enumerate}
 \item No new independent coordinates arise, but
 \begin{equation}\label{c5:rr-L}
  \left.\frac{dP_{E(\delta)}}{d\delta}\right|_0=
  H^+BQ_E+Q_EB^*(H^+)^* .
 \end{equation}
 \item Therefore the leading increment of $a_S$ equals $2\delta\operatorname{tr}(P_SH^+BQ_E)$.
 \item It is positive if the class contribution exceeds in absolute value the remainder one.
 \item At unchanged rank the accessibility for the orthogonal complement of $S$ decreases by the same amount.
\end{enumerate}
\end{proposition}
\begin{proof}
The proof is given in Appendix~\ref{c5:alg-birth-proof}.
\end{proof}

If a reader (Definition~\ref{p03a:d4}) is completely zero, the gradient of the first step does not reach the parameters that compute its inputs: the signal to them passes through the reader itself. Therefore, in a completely zero independent reader (Definition~\ref{c5:two-factor}) the first signal to its inputs may be of second order.

\begin{definition}[Upstream signal]\label{c5:x2-upstream-def}
Let an independent reader with matrix $W$ read inputs $H(\psi)$ that are computed by parameters $\psi$. The \emph{upstream signal} is the change of the inputs $H$ under gradient descent, that is, the part of the training signal that reaches the computation of the inputs of the reader.
\end{definition}

\begin{proposition}[Second-order upstream signal]\label{c5:x2-upstream}
Consider $n$ steps of ordinary GD with constant step $\eta$ and a locally Lipschitz Hessian of the risk, and put $\tau=n\eta$.
\begin{enumerate}
 \item The following decomposition holds:
 \begin{equation}\label{c5:rr-M}
  \theta_n=\theta_0-\tau g_0+\binom n2\eta^2Dg_0[g_0]+O(\tau^3).
 \end{equation}
 \item For an independent $W$ and inputs $H(\psi)$, $W_0=0$, $J=D_\psi H$, the leading upstream correction to $H$ equals $\binom n2\eta^2 JJ^*(H_0z_0^*z_0)$.
 \item A nonzero normal block of this correction satisfies Proposition~\ref{c5:rr-K}.
 \item If $JJ^*$ preserves the space of class tables and $z_0$ belongs to it, the leading term is of class type.
\end{enumerate}
Here
\begin{itemize}
 \item $n$~--- the number of descent steps (in this proposition, and not the number of classes);
 \item $\theta_n$~--- the parameters after $n$ steps, $g_0$~--- the gradient of the risk at the initial point, and $Dg_0[g_0]$~--- the derivative of the gradient in the direction $g_0$;
 \item $W_0,H_0$~--- the initial reader matrix and the table of inputs, and $z_0$~--- the initial residual (not the mean state of Definition~\ref{c5:s6-1});
 \item $J$~--- the derivative of the table of inputs with respect to the parameters $\psi$, and $J^*$~--- the adjoint map.
\end{itemize}
\end{proposition}
\begin{proof}
The proof is given in Appendix~\ref{c5:alg-birth-proof}. Item~3 is an application of Proposition~\ref{c5:rr-K} to this correction.
\end{proof}

Zero signals and higher orders are not excluded. The cost of acquisition (Definition~\ref{c5:learning-cost}) of a new singular direction with a correction of scale $\varepsilon$ equals $\varepsilon^2/(\delta^2s_j^2)(1+o(1))$ for an actual free reading. This is a comparison of scales, and not a promise of monotonicity of training.

\subsection{What Is Read from the Record and What Is Recognized Anew}
\label{c5:measurement}

The record $j(t)$ is given at the early boundary. We now separate two parts of the response of the continuation: the part that follows the record, and the part that the continuation obtains anew from the residual of the recipient. First we define the tables of responses (Definition~\ref{c5:x2-tables}) and the measure of repeated recognition (Definition~\ref{c5:rho}). Then we introduce the participation of the record (Definition~\ref{c5:x2-participation}) and prove the lemma on the sign of participation (Lemma~\ref{c5:r0}) and the lemma on the bypass (Lemma~\ref{c5:sk0}). Theorem~\ref{c5:sk1} unites these estimates and gives the test by substitution.

The substitution is understood as an actual intervention in the sense of Definition~\ref{ltint:p00:f11}; when two encodings are compared, the domains and the other live arguments are preserved according to Definition~\ref{ltint:p00:f12}. By itself this does not prove a natural causal use of the representation.

To separate the response that follows the record from the response obtained from the residual, we compare the responses of the continuation to states with substituted records. These responses are collected into tables.

\begin{definition}[Tables of responses to the substitution]\label{c5:x2-tables}
Let $O$ be a group of ports (Definition~\ref{c5:events}), a complete live boundary or the output. The actual composition of the computation from the early boundary $\zeta_A$ to $O$ at the context $c$ is denoted by $G_{O,c}$. We introduce the tables
\begin{align*}
 W_O(t,x,c)&=G_{O,c}(Z^t(x)) &&\text{--- the response for the recipient},\\
 m_O(t,s',c)&=\mathbb E[W_O(t,x,c)\mid S(x)=s'] &&\text{--- the recipient class mean},\\
 \mathcal V_O(t,c)&=\mathbb E_x W_O(t,x,c),\qquad
 \widetilde{\mathcal V}_O(x,c)=\mathcal V_O(S(x),c) &&\text{--- the response to the record}.
\end{align*}
Here
\begin{itemize}
 \item $W_O(t,x,c)$~--- the response for an individual recipient $x$ when the record of the donor class $t\in T$ is substituted (Definition~\ref{c5:x2-subst});
 \item $m_O(t,s',c)$~--- the same response averaged over the class of recipients $s'$;
 \item $\mathcal V_O(t,c)$~--- the same response averaged over all recipients irrespective of the donor; we call it the \emph{response to the record} of the class $t$;
 \item $\widetilde{\mathcal V}_O(x,c)$~--- the response to the own record of the prefix $x$, written as a table of the prefix and the context.
\end{itemize}
The \emph{natural table} of the group $O$ is the diagonal $O(x,c)=W_O(S(x),x,c)$.
\end{definition}

If the record is unchanged and the difference between the classes of recipients nevertheless remains in the response, then this difference is obtained by the continuation from the residual of the recipient. Its size serves as the measure of repeated recognition.

\begin{definition}[Repeated recognition]\label{c5:rho}
For an unchanged record $j(t)$ there remains the difference
\begin{align*}
 \rho_O(t)^2&=\|QW_O(t,\cdot,\cdot)\|^2\\
 &=\sum_{s'}\pi_{s'}\|P_C^0[m_O(t,s',\cdot)-\mathcal V_O(t,\cdot)]\|_\nu^2.
\end{align*}
The quantity $\rho_O(t)$ is called the \emph{repeated recognition} in the chosen observation $O$ for the record of the class $t$. We put
\begin{align*}
 \bar\rho_O^2&=\sum_s\pi_s\rho_O(s)^2 &&\text{--- the mean over the donor classes},\\
 \widehat\rho_O^2&=\sum_s(1-\pi_s)\rho_O(s)^2 &&\text{--- the mean with weights $1-\pi_s$},\\
 \rho_O^{\max}&=\max_{t\in T}\rho_O(t) &&\text{--- the largest value},\\
 a_O^{\rm val}&=\|Q\widetilde{\mathcal V}_O\| &&\text{--- the projection of the response to the record}.
\end{align*}
Here
\begin{itemize}
 \item $\pi_{s'}$~--- the mass of the class $s'$ (Definition~\ref{c5:target}), and $\|\cdot\|_\nu$~--- the root-mean-square norm over the contexts with weights $\nu$;
 \item $\bar\rho_O$~--- the repeated recognition averaged over the classes of the donor with their masses;
 \item $\widehat\rho_O$~--- the same with weights $1-\pi_s$, which enter the estimates of Theorem~\ref{c5:sk1};
 \item $\rho_O^{\max}$~--- the largest repeated recognition over all $t\in T$, including deletion;
 \item $a_O^{\rm val}$~--- the norm of the projection of the response to the record.
\end{itemize}
If $\rho^{\max}_{Y_i}\le\kappa_i$ we say that the unit $i$ is \emph{formed from the value of the lower one} with accuracy $\kappa_i$ by the given criterion; here $Y_i$ is the output of the observation of the use $i$.
\end{definition}

The recovery of a response after ablation of a component by means of other components
was observed in language models and called self-repair
\cite[Sect.~2]{c5-mcgrath}, \cite[Sect.~2.1]{c5-rushing}. The quantity
$\rho_O(\varnothing)$ measures the part of the difference of classes that remains
in the observation $O$ after deletion of the record and is therefore obtained from the residual of the recipient.
In~\cite[formula~(2)]{p03b-willoughby2026} the effects of interventions
on a selected part of the messages and on the whole group are compared. For our
problem the sign of the change in the direction of the natural difference is important.

The deletion of the record changes the response, and this change can be projected onto the direction of the natural difference of the classes. The sign of the projection shows whether the deletion weakens the difference or strengthens it.

\begin{definition}[Participation of the record]\label{c5:x2-participation}
Let $a_O=\|QO\|>0$ and $d_O=QO/a_O$. In contrast to the vector $j(s)$, the following two numbers refer to the response of the continuation:
\begin{align*}
 j_O&=\langle d_O,QO-QW_O(\varnothing)\rangle &&\text{--- the participation of the record},\\
 j_O^{\rm val}&=\langle d_O,Q\widetilde{\mathcal V}_O\rangle &&\text{--- the projection of the response to the record}.
\end{align*}
Here
\begin{itemize}
 \item $a_O$~--- the size of the natural difference in the observation $O$, and $d_O$~--- its unit direction;
 \item $j_O$~--- the \emph{participation} of the record: the loss in the natural direction when the record is deleted;
 \item $j_O^{\rm val}$~--- the projection of the response that follows the value of the record onto the same direction.
\end{itemize}
When it is necessary to indicate whose record is deleted, we write $j_{A\to O}=j_O$. For the deletion of the whole $Q$-component at a later complete live boundary $k$ in Theorem~\ref{c5:sk3} the analogous quantity is denoted $j_{k\to Y}$.
\end{definition}

\begin{lemma}[Sign of participation]\label{c5:r0}
In the notation of Definition~\ref{c5:x2-participation} the following holds.
\begin{enumerate}
 \item $j_O\ge a_O-\rho_O(\varnothing)$.
 \item In particular, at the output, if $\varepsilon+\rho_Y(\varnothing)<a_*$ the participation is positive.
 \item If $\varepsilon+2\rho_Y(\varnothing)<a_*$ we have $j_Y>a/2$.
\end{enumerate}
\end{lemma}
\begin{proof}
\textit{Item~1.} The first term in $j_O$ equals $\langle d_O,QO\rangle=a_O$. The subtracted scalar product does not exceed $\rho_O(\varnothing)$ by the Cauchy--Schwarz inequality.

\textit{Items~2 and~3.} At the output $a\ge a_*-\varepsilon$, and therefore by item~1 we have $j_Y\ge a_*-\varepsilon-\rho_Y(\varnothing)$. Under the first condition the right-hand side is positive. Under the second condition $a>2\rho_Y(\varnothing)$, and item~1 gives $j_Y>a/2$.
\end{proof}

If no path leads from the record to a port, its response is the same for any record, and its entire difference of classes is obtained from the residual. The following lemma records this observation quantitatively.

\begin{lemma}[Bypass]\label{c5:sk0}
Let there be no path from the output group $A$ to a port $P$.
\begin{enumerate}
 \item $\rho_P(t)=\|QP\|$ for all $t$.
 \item $Q\widetilde{\mathcal V}_P=0$.
 \item On a complete live boundary $\zeta_k$ the sum of $\|QP\|^2$ over such ports does not exceed $\rho_k(t)^2$, where $\rho_k$ is the repeated recognition for $O=\zeta_k$.
\end{enumerate}
\end{lemma}
\begin{proof}
On the boundary only the marked group changes. By induction along the graph, every event without a path from it keeps all its arguments. Hence $W_P(t,x,c)=P(x,c)$, which gives item~1, and averaging over $x$ destroys the dependence on the class, which gives item~2. For item~3 we add the squared norms of disjoint coordinates.
\end{proof}

The following theorem compares the natural table with the response to the record and with the table of the language. All its estimates are expressed through the repeated recognition: the smaller it is, the more accurately the response follows the record.

\begin{theorem}[Decomposition and test by substitution]\label{c5:sk1}
For each group $O$ and the standard output $Y$ the following statements hold.
\begin{enumerate}
\item\label{c5:sk1-1} The difference between the natural table and the response to the record
satisfies the estimate
\[
 \|QO-Q\widetilde{\mathcal V}_O\|\le\widehat\rho_O .
\]
\item\label{c5:sk1-2} For $a_O>0$ we have
\[
 j_O\ge a_O-\rho_O(\varnothing),\qquad
 a_O^{\rm val}\ge j_O^{\rm val}\ge a_O-\widehat\rho_O .
\]
\item\label{c5:sk1-3} The response to the record reproduces the change of the language
table with the error estimate
\[
 \left(\sum_s\pi_s\|P_C^0[\mathcal V_Y(s,\cdot)-f(s,\cdot)]\|_\nu^2
 \right)^{1/2}\le\widehat\rho_Y+\varepsilon .
\]
\item\label{c5:sk1-4} For independent classes of the donor $s$ and of the recipient
$s'$ the substitution error at the level of means satisfies
\begin{align*}
 (\varepsilon^{\rm swap})^2
 &=\sum_{s,s'}\pi_s\pi_{s'}\|P_C^0[m_Y(s,s',\cdot)-f(s,\cdot)]\|_\nu^2,\\
 \bar\rho_Y&\le\varepsilon^{\rm swap}
 \le\sqrt{\bar\rho_Y^2+(\widehat\rho_Y+\varepsilon)^2}.
\end{align*}
\item\label{c5:sk1-5} We put
\[
 \delta_s=\sqrt{\frac{1-\pi_s}{\pi_s}}\,\rho_Y(s)
       +\|P_C^0[m_Y(s,s,\cdot)-f(s,\cdot)]\|_\nu .
\]
If $\|P_C^0[f(s,\cdot)-f(s',\cdot)]\|_\nu>\delta_s+\delta_{s'}$,
then the responses $\mathcal V_Y(s,\cdot)$ and $\mathcal V_Y(s',\cdot)$ are distinct
and $j(s)\ne j(s')$.
\end{enumerate}
Here $\varepsilon^{\rm swap}$ is the substitution error at the level of means, and $\delta_s$ is the bound on the error of the mean response for the donor class $s$.
\end{theorem}
\begin{proof}
\textit{Item~1.} For fixed $s$ we introduce
$\beta_s=P_C^0[m_O(s,s,\cdot)-\mathcal V_O(s,\cdot)]$ and
$\chi_s=\mathbf 1_{\{S=s\}}-\pi_s$. Since $\chi_s\in U$, we have
\[
 \pi_s\beta_s=\mathbb E_x[\chi_s(x)QW_O(s,x,\cdot)],\qquad
 \|\beta_s\|_\nu\le
 \sqrt{\frac{1-\pi_s}{\pi_s}}\,\rho_O(s).
\]
Here we used the self-adjointness of $P_U$ and the equality
$\|\chi_s\|^2=\pi_s(1-\pi_s)$. The difference in the first item is
$P_U\beta_{S(x)}$. Squaring the estimate and averaging over $\pi$,
we obtain the first item.

\textit{Item~2.} The projection onto the unit direction and
Lemma~\ref{c5:r0} give the second item.

\textit{Item~3.} For $Y$ we add to the error of the passage from $\mathcal V_Y(s)$ to $m_Y(s,s)$
the error of the natural diagonal. The norm of the latter with respect to $\pi$ does not exceed
$\varepsilon$, since the conditional average and $P_C^0$ are contractions.

\textit{Item~4.} For fixed $s$ we center
$P_C^0m_Y(s,s')$ over $s'$. The squared error equals the sum of the variance
and the squared bias of the mean relative to $P_C^0f(s)$. The first part
after averaging is $\bar\rho_Y^2$, and for the second we apply the third item.

\textit{Item~5.} The pointwise-in-$s$ estimate of the error of the mean is bounded from above by
$\delta_s$. With identical records we would obtain identical responses,
which contradicts the strict separation by the triangle inequality.
\end{proof}

The factor at $\rho_Y(s)$ shows that a rare class requires a more
precise test. Moreover, in item~\ref{c5:sk1-4} the averaging within a
class precedes the squaring. The errors of two recipients of the same
class may cancel each other. We return to the estimate for individual recipients
in Subsection~\ref{c5:budgets}.

\subsection{How to Find the Act in Which the Value Is Read}
\label{c5:local}

The passage from a result at the output to the place of its formation requires two
different observations. First we examine the ports of the event itself (Theorem~\ref{c5:sk2}). Then we suppose
that only a whole boundary between it and the output is available to us (Proposition~\ref{c5:ou} and Theorem~\ref{c5:sk3}). Corollaries~\ref{c5:sk3-prime} and~\ref{c5:sk6} point out the first event where the record is connected with the context, and Remark~\ref{c5:square} shows that deleting and replacing the record test different things. At the end of the subsection we consider when a bounded width of the interface forces the representation to be invariant (Definition~\ref{c5:x2-affine}, Propositions~\ref{c5:x2-saturation}--\ref{c5:x2-nonlinear}).

The place where the continuation uses the recorded value is one of the events of the computation. To speak about it, we introduce a separate name.

\begin{definition}[Act of reading]\label{c5:x2-act}
An \emph{act of reading}, or simply an \emph{act}, is an event (Definition~\ref{c5:events}) regarded as the place where the continuation reads the record $j(t)$ (Definition~\ref{c5:s6-1}). A \emph{natural act} is such an event of the natural computation (Definition~\ref{c5:natural}).
\end{definition}

An act of reading must satisfy two requirements: its output carries the natural difference, and the difference at its output follows the record. The following theorem checks both requirements on the ports of a single event.

\begin{theorem}[Reading in a natural act]\label{c5:sk2}
Let, on natural data, all inputs of the event $B$ after $\zeta_A$
have zero $Q$-projection, and for its output $O_B$ let
\[
 a_B=\|QO_B\|>0,\qquad
 \rho_B(\varnothing)<a_B,\qquad \widehat\rho_B<a_B .
\]
Then the following statements hold.
\begin{enumerate}
 \item $B$ is nonaffine in its inputs on the natural region.
 \item $B$ is a descendant of $A$.
 \item At least one of its inputs, for a fixed recipient and context, changes with the substituted record.
 \item For the same $B$ we have
 \begin{align*}
  j_{A\to B}=j_B&\ge a_B-\rho_B(\varnothing)>0,\\
  \|QO_B-Q\widetilde{\mathcal V}_B\|&\le\widehat\rho_B,\qquad
  j_B^{\rm val}\ge a_B-\widehat\rho_B>0 .
 \end{align*}
\end{enumerate}
Here the quantities with the index $B$ are taken for the observation $O=O_B$ (Definitions~\ref{c5:rho} and~\ref{c5:x2-participation}).
\end{theorem}
\begin{proof}
\textit{Item~1.} An affine combination of the inputs would preserve the zero projection.

\textit{Item~2.} The absence of a path from $A$ would contradict Lemma~\ref{c5:sk0} already for the deletion.

\textit{Item~4.} The estimates follow from Theorem~\ref{c5:sk1}.

\textit{Item~3.} If all input tables for all recipients and contexts were constant in $t$, then $\mathcal V_B$ would also be constant in $t$, whence $j_B^{\rm val}=0$, contrary to item~4.
\end{proof}

If the ports of the event are inaccessible and only the complete live boundary immediately after it is known, the participation of the event can be estimated through an affine approximation of the remaining part of the computation.

\begin{proposition}[Test by two boundaries]\label{c5:ou}
On the complete live boundary immediately after $B$ we write $V=(O_B,W)$,
where $QW=0$. The inputs of $B$ have zero projection. Let $Y=K(V)$, where
all live arguments of $K$ are included in $V$. We choose an affine approximation
$b+LV$ and independent bounds
\[
 \beta_B\ge\rho_B(\varnothing),\qquad
 D_B\ge\|Q[K(V)-b-LV]\|,\qquad
 \ell_B=\|L|_{E_B}\|,
\]
where $E_B$ is the space of outputs of $B$.
\begin{enumerate}
 \item If $a_*-\varepsilon>D_B+\ell_B\beta_B$, then
 \begin{align*}
  a_B&\ge (a_*-\varepsilon-D_B)/\ell_B>\beta_B,\\
  j_{A\to B}&\ge(a_*-\varepsilon-D_B)/\ell_B-\beta_B>0,\\
  \|(L|_{E_B})QO_B-QF_*\|&\le\varepsilon+D_B .
 \end{align*}
 \item If the same condition holds with the term $\ell_B\beta_B$ doubled, then $j_{A\to B}>a_B/2$.
\end{enumerate}
Here
\begin{itemize}
 \item $V$~--- the full state of the boundary after $B$, $O_B$~--- the output of $B$, and $W$~--- the remaining live arguments of the boundary;
 \item $K$~--- the actual continuation from this boundary to the output $Y$;
 \item $b+LV$~--- the affine approximation of the continuation;
 \item $\beta_B$~--- the bound on the repeated recognition at the output of $B$ after the record is deleted;
 \item $D_B$~--- the bound on the nonlinear part of the continuation after the projection $Q$;
 \item $\ell_B$~--- the norm of the linear part of the approximation on the outputs of $B$.
\end{itemize}
\end{proposition}
\begin{proof}
After the projection there remain $(L|_{E_B})QO_B$ and an error of norm at most
$D_B$. Therefore $a_*-\varepsilon\le\ell_B a_B+D_B$, which excludes
$\ell_B=0$. Division and Lemma~\ref{c5:r0} give the result. In particular,
for $h(v)=K(v)-b-Lv$ one can take
$D_B=\operatorname{Lip}(h)(\mathbb E\|V-\mathbb EV\|^2)^{1/2}$.
Indeed, $Q$ annihilates a constant, and the variance equals half the
mean square of the difference of two independent copies.
\end{proof}

The same technique applies to any later complete live boundary: its whole $Q$-component is deleted, and the response before and after the deletion is compared.

\begin{theorem}[Use on the complete live boundary]\label{c5:sk3}
Let $V_k$ be the state of a later complete live boundary,
$Y=K_k(V_k)$. We now delete on this boundary the whole component $QV_k$.
Admissibility of this operation is also required. We put
\begin{align*}
 \gamma_k&=\|QK_k(V_k-QV_k)\| &&\text{--- the projection of the response after the deletion},\\
 \Delta_k&=Q[K_k(V_k)-K_k(V_k-QV_k)] &&\text{--- the change of the response under the deletion},\\
 \lambda_k&=\|\Delta_k\|/\|QV_k\|\quad\text{for }QV_k\ne0 &&\text{--- the secant coefficient}.
\end{align*}
For $QV_k=0$ we put $\lambda_k=0$.
\begin{enumerate}
 \item If $\lambda_k>0$ and $\lambda_k\widehat\rho_k+\gamma_k<a_*-\varepsilon$, then
 \begin{align*}
  \|QV_k\|&\ge (a_*-\varepsilon-\gamma_k)/\lambda_k,\\
  a_k^{\rm val}&\ge (a_*-\varepsilon-\gamma_k)/\lambda_k-\widehat\rho_k>0,\\
  \|QV_k-Q\widetilde{\mathcal V}_k\|&\le\widehat\rho_k,\\
  j_{k\to Y}=\langle QY/a,\Delta_k\rangle&\ge a_*-\varepsilon-\gamma_k,\qquad
  \|\Delta_k-QF_*\|\le\varepsilon+\gamma_k .
 \end{align*}
 \item The total norm of the projections of the bypass ports in the direct sum does not exceed $\min_t\rho_k(t)$.
 \item For $j_{A\to k}>0$ it suffices additionally that $\lambda_k\rho_k(\varnothing)+\gamma_k<a_*-\varepsilon$.
\end{enumerate}
Here $K_k$ is the actual continuation from the boundary $k$ to the output, the quantities with the index $k$ are taken for $O=\zeta_k$, and the \emph{bypass ports} are the ports of the boundary to which there is no path from the output group $A$.
\end{theorem}
\begin{proof}
We decompose $QY=\Delta_k+QK_k(V_k-QV_k)$. The norm of the first term
equals $\lambda_k\|QV_k\|$, and that of the second equals $\gamma_k$.
Hence the first estimate, both estimates for the output and the equality $a=\gamma_k$
for a zero secant. The rest is given by Theorem~\ref{c5:sk1} and
Lemmas~\ref{c5:sk0}, \ref{c5:r0}. For $\beta_k\ge\rho_k(\varnothing)$
the condition $2\lambda_k\beta_k+\gamma_k<a_*-\varepsilon$ gives
$j_{A\to k}>\|QV_k\|/2$.
\end{proof}

For the last boundary before the affine reading $\gamma_N=0$ because of
$Q^2=Q$. If $\lambda_N\beta_N<a_*-\varepsilon$, there exists a first
boundary where the test $\lambda_k\beta_k+\gamma_k<a_*-\varepsilon$ holds.
It indicates where participation could first be certified. Earlier, other nonzero
projections may already have arisen, including on a bypass branch.
The effect of a joint intervention may include an interaction
with the bypass~\cite[Proposition~3.1]{p03b-vaidyanathan2026}.

The response to the record becomes nonzero only where the value of the record first meets the context. The following corollary points out this event.

\begin{corollary}[First connection of the record with the context]\label{c5:sk3-prime}
Let $a_O^{\rm val}>0$.
\begin{enumerate}
 \item Up to and including the group $O$ there is a first event $E$ with $Q\widetilde{\mathcal V}_E\ne0$.
 \item It is a descendant of $A$.
 \item It is nonaffine on the region of mixed states (Definition~\ref{c5:x2-subst}).
\end{enumerate}
\end{corollary}
\begin{proof}
When averaging over the recipient at the initial boundary, no port depends
simultaneously on the donor and on the context. An affine operator with constant
coefficients preserves this absence of a joint component; this gives items~1 and~3.
The existence of a path follows from Lemma~\ref{c5:sk0}.
\end{proof}

If the repeated recognition is small for all records, all estimates of Theorem~\ref{c5:sk1} are expressed through a single accuracy $\kappa$.

\begin{corollary}[Formation from the value]\label{c5:sk6}
Let $\rho_{Y_i}^{\max}\le\kappa_i$ and $c_n=\sqrt{n-1}$.
For this use, dropping the index $i$, we obtain the following.
\begin{enumerate}
 \item The following estimates hold:
 \begin{align*}
  \|QY-Q\widetilde{\mathcal V}_Y\|&\le c_n\kappa,&
  a_Y^{\rm val}&\ge a_*-\varepsilon-c_n\kappa,\\
  j_Y&\ge a_*-\varepsilon-\kappa,&
  \varepsilon^{\rm swap}&\le\sqrt{\kappa^2+(c_n\kappa+\varepsilon)^2}.
 \end{align*}
 \item The estimate of the error of the mean in item~\ref{c5:sk1-3} is bounded from above by $c_n\kappa+\varepsilon$.
 \item The separation from item~\ref{c5:sk1-5} implies distinguishability of the records.
 \item For $a_*>\varepsilon+c_n\kappa$ the act from Corollary~\ref{c5:sk3-prime} exists.
 \item To attribute the properties of reading to a chosen natural act $B$, it suffices to verify both local conditions of Theorem~\ref{c5:sk2}.
\end{enumerate}
\end{corollary}
\begin{proof}
We have $\bar\rho_Y\le\kappa$, $\rho_Y(\varnothing)\le\kappa$ and
$\widehat\rho_Y^2\le\sum_s(1-\pi_s)\kappa^2=(n-1)\kappa^2$.
We substitute them into Theorem~\ref{c5:sk1} and apply both indicated results.
For an undefined direction $a=0$ the estimate for $j_Y$ is omitted.
\end{proof}

Deleting the record and replacing it test different things: deletion may destroy the computation even if the value of the record is not used in it. The following example shows this.

\begin{remark}[Reading the sign]\label{c5:square}
Let $u,v,c$ be independent and equal to $\pm1$ with equal probabilities.
For $S=uv$ we keep on the boundary $(h,u,v)$, where $h=S$, and then compute
$h^2uvc$. On natural data the output equals $Sc$, when $h$ is deleted
it equals zero, and $j_Y=1$. However, replacing $h=1$ by $h=-1$ changes nothing.
Here $\mathcal V_Y(s,c)=0$ and $\rho_Y(s)=1$ for both signs.
The record permits the computation, but the sign of the relation is computed anew.
\end{remark}

\paragraph{Resource saturation and forced invariance.}
The width of an interface bounds the rank of the table that it is able to read. If the width is smaller than the rank of the language table, the risk is bounded from below. If the width suffices for exactly this rank, exact reading forces the representations of the prefixes of one class to coincide. First, a shared affine interface and the language table are fixed.

\begin{definition}[Shared affine interface and the language table]\label{c5:x2-affine}
Let a complete actual shared affine interface $\ell_{xc}=b_c+O_c a_x$ cover all declared contexts. The pairs $(x,c)$ belong to a common finite natural catalog (Definition~\ref{c4:r-realizations}), $w_{xc}>0$, $w_{\min}=\min_{xc}w_{xc}$, $p_{\min}=\min_{x,c,k}p_{xc,k}>0$. The other live arguments are fixed for $c$ or are included in the full interface. In an auxiliary unweighted geometry we put $Q=I-\mathbf1\mathbf1^*/|X|$, $H=[a_x]_x Q$, $T=FQ=OH$. The natural weights of the risk are not changed.
Here
\begin{itemize}
 \item $\ell_{xc}$~--- the logits for the pair of a prefix $x$ and a context $c$, $b_c$~--- the shift, $O_c$~--- the reading matrix of the context $c$, and $a_x$~--- the representation of the prefix $x$;
 \item $w_{xc}$~--- the weights of the pairs of the catalog, and $p_{xc,k}$~--- the target probability of the symbol $k$ after the pair $(x,c)$;
 \item $Q$~--- the centering over the prefixes (in this item, and not the projector of Definition~\ref{c5:contrasts});
 \item $H$~--- the centered table of representations;
 \item $F$~--- the table of logits centered over the vocabulary for all $c$, and $O$~--- the vertical stacking of the $O_c$; the matrices $O_c$ are taken centered over the vocabulary, which does not change the probabilities;
 \item $T_*=F_*Q$~--- the independent language table built from the target centered logits $F_*$, and $r=\operatorname{rank}T_*>0$;
 \item $m$~--- the physical width, that is, the dimension of the representation $a_x$.
\end{itemize}
\end{definition}

\begin{proposition}[Saturation of the width]\label{c5:x2-saturation}
In the notation of Definition~\ref{c5:x2-affine} the following statements hold.
\begin{enumerate}
 \item For $m<r$, from the Eckart--Young estimate~\cite{c4-ey} and control of the logits by the expected risk we obtain a strict lower bound
 \begin{equation}\label{c5:rr-T1}
  L_Z\geq\frac{w_{\min}p_{\min}^2}{8}
  \min\{1,\sum_{j>m}\sigma_j(T_*)^2\}>0 .
 \end{equation}
 \item For $T=T_*$ and $\operatorname{rank}H=k\leq m$
 \[
  S_*=\operatorname{row}T_*\subseteq\operatorname{row}H,\qquad
  \operatorname{rank}(H(I-P_{S_*}))=k-r .
 \]
 \item Consequently, for $k=r$ an identical target signature implies an identical actual representation, and a different one implies a different one.
 \item For $\varepsilon=\|T-T_*\|_F<\sigma_*=\sigma_r(T_*)$, $k\leq r$
 \begin{equation}\label{c5:rr-T3}
  \sigma_{\min}(O|_{\operatorname{im}H})\geq
  \frac{\sigma_*-\varepsilon}{\|H\|_{\rm op}},\qquad
  \|H(I-P_{S_*})\|_F\leq\frac{\|H\|_{\rm op}\varepsilon}{\sigma_*-\varepsilon}.
 \end{equation}
 \item For independent roles $S_*=\bigoplus_iS_i$ in a fully compatible product the $L_i=H(S_i)$ form a direct sum; the projector onto $L_i$ along the others equals $(H|_{S_*})P_{S_i}(H|_{S_*})^{-1}$.
\end{enumerate}
Here $L_Z$ is the excess of the natural NLL (Definition~\ref{c5:natural}) on the catalog, $\sigma_j$ are the singular values, $S_*$ is the row space of the language table, $P_{S_*}$ is the projector onto it, $\varepsilon$ is the error of the table of logits (in this item), and $S_i$ are the row spaces corresponding to the individual roles.
\end{proposition}
\begin{proof}
The details and the quantitative form are given in Appendix~\ref{c5:alg-tight-proof}.
\end{proof}

For bounded scales and vanishing natural error, item~4 implies completeness of the invariant on the given boundary, and not identity of the encodings of all layers. The physical admissibility of the substitution in item~5 does not follow from the formula. In particular, even in the exact saturated case the code may be distributed: the coordinates $(s+t,s-t)$ with actual readers $(a_1+a_2)/2$ and $(a_1-a_2)/2$ separate two roles without separating the coordinates by roles. The rank limit does not carry over to an arbitrary nonlinear reading.

For $m=r$ and a sufficiently small natural error, the accessibility
of a tangent correction to the current rank may be sufficient
even without a previously acquired row space.

\begin{proposition}[Tangent acquisition at width equal to the rank]\label{c5:x2-tangent}
Let $m=r$. For $d=F_*-F$ we denote by $Q_L,Q_E$ the projectors onto the complements of the column and row spaces of $T$.
\begin{enumerate}
 \item The normal component $N=Q_L(T_*-T)Q_E$ (the normal projection to the manifold of matrices of fixed rank, see~\cite[Proposition~2.1, formulas~(2.2)--(2.5)]{ltint-alg-vandereycken2013}) satisfies $\|N\|_F\leq\|d\|_F^2/\sigma_*$.
 \item If $d-N$ has an actual preimage of norm at most $\|d-N\|/s$, and $\|d\|\leq\mu\sigma_*/(4M)$, where $\mu,M$ are the lower and upper curvatures of the risk, then $\|g_Z\|^2\geq\mu s^2 L_Z/8$.
 \item Substitution into~\eqref{c5:rr-N} gives the decay coefficient $\eta(1-\rho)\mu s^2/16$.
\end{enumerate}
Here $d$ is the error of the logits, $s>0$ is the bound on the invertibility of the actual Jacobian on the required direction, $g_Z$ is the gradient of the risk of the labeled sample, $L_Z$ is the excess of the natural NLL on it (the quantity $\mathcal L_Z$ of Theorem~\ref{c5:rr-H}), and $\eta$ and $\rho$ are the step and the interaction constant from~\eqref{c5:rr-N}.
\end{proposition}
\begin{proof}
The proof is given in Appendix~\ref{c5:alg-tight-proof}.
\end{proof}

This is a local result in the declared region, and not a proof of entering it from an arbitrary start.

The width of an interface not only bounds the rank: at a local minimum, under an accessible signal, it is used completely. The following proposition concerns a two-factor interface (Definition~\ref{c5:two-factor}).

\begin{proposition}[Saturation under an accessible signal]\label{c5:rr-V}
In an actual independently adjustable two-factor interface
$T=OA$, let $\langle G,ab^*\rangle=-\gamma<0$ be accessible,
where $G=\nabla_T R$. Let, for each unit zero direction,
the joint small paths indicated in the proof be accessible with an arbitrary
fixed $c>0$ in the actual independent parameters
with preservation of the other functions. Then at a local minimum
$\operatorname{rank}O=\operatorname{rank}A=m$.
Here
\begin{itemize}
 \item $O$~--- the reading factor, $A$~--- the table of the producer, and $m$~--- the width of the interface;
 \item $G$~--- the gradient of the risk with respect to the table $T$, $a,b$~--- unit vectors, and $\gamma>0$;
 \item a \emph{zero direction} is a unit vector $e$ with $Oe=0$ or $e^*A=0$.
\end{itemize}
\end{proposition}
\begin{proof}
Indeed, for $Oe=0$ with unit $e$ we take
$O_t=O+tae^*$, $A_t=A+cteb^*$.
At stationarity the second term of the change of the risk equals
$t^2(-c\gamma+D^2R[ae^*A,ae^*A]/2)$, which is negative for sufficiently
large fixed $c$. For $e^*A=0$ the scales are changed symmetrically.
\end{proof}

An actual realization of a second-order path is needed; the
derivative alone is insufficient. In an affine interface, when the
target residual is accessible over the rows of the producer, a positive error
gives such a signal by convexity of the NLL. Strict saddle points
are excluded for almost all starts only under the standard conditions
of the strict saddle avoidance theorem~\cite[Theorems~2--3]{ltint-alg-panageas2017}
(smoothness, a bound on the Hessian in the corresponding invariant region,
a sufficiently small step, absolutely continuous initialization and
convergence); convergence itself and the absence of bad minima
do not follow from this.

The variability of representations within a class is not needed for the prediction if the weights of the uses of the class are distributed in the same way over the contexts. Ordinary training eliminates such variability when a correction to it is accessible.

\begin{proposition}[Invariance under a nonzero deficit]\label{c5:rr-W}
Let the weights of actual uses of one class factorize as
$w_{xc}=w_xv_{s,c}$, let $\bar a_s$ be the weighted average, $v_x=a_x-\bar a_s$.
For a shared affine reader we put
$V=\sum_{xc} w_{xc}\|O_cv_x\|^2$.
Let the correction $\delta a_x=-v_x$ be accessible with preservation of the remaining
functions, and let $u$ be the change of the parameters that realizes it.
\begin{enumerate}
 \item For a lower curvature $\mu>0$ we have $DR[u]\leq-\mu V$.
 \item At a local minimum $V=0$.
 \item For an injective aggregate reader on the variations, $v_x=0$.
 \item If $\|u\|\leq C\sqrt V$ and with sufficient descent, $\sum_t V_t<\infty$ for uniform constants.
\end{enumerate}
Here $v_{s,c}$ is the distribution of the uses of the class $s$ over the contexts, $\bar a_s$ is the average of $a_x$ over the prefixes of the class $s$ with weights $w_x$, $v_x$ is the deviation of the representation from this average, and $V$ is the weighted variability visible to the reader.
\end{proposition}
\begin{proof}
The proof is given in Appendix~\ref{c5:alg-tight-proof}.
\end{proof}

The factorization of the weights follows from the equality of the required conditional laws
of the intermediate prefixes, and not from the equality of the final prediction alone.
If the weights do not factorize, the variability may be preserved.

\begin{proposition}[Unbalanced weights]\label{c5:x2-unbalanced}
For unbalanced weights $\widehat w=w_xv_{s,c}$ we put
$\beta^2=\sum_{xc}(w_{xc}-\widehat w_{xc})^2
\|q_{xc}-p_{sc}\|^2/\widehat w_{xc}$.
Then, under the conditions of Proposition~\ref{c5:rr-W} with the weights $\widehat w$ in the definition of the variability $\widehat V$, we have $\|g\|\geq(\mu\sqrt{\widehat V}-\beta)_+/C$.
Here $q_{xc}$ is the prediction of the model, $p_{sc}$ is the target law of the class $s$ in the context $c$, $g$ is the gradient of the risk, and $(\cdot)_+$ is the positive part.
\end{proposition}
\begin{proof}
The proof is given in Appendix~\ref{c5:alg-tight-proof}.
\end{proof}

A nonzero imbalance may preserve variability. The same conclusion holds for a nonlinear reader if the curvature of the softmax dominates the nonlinearity of the reading.

\begin{proposition}[Nonlinear reader]\label{c5:x2-nonlinear}
Let $\ell_c(a)$ be a general nonlinear actual reader, and let the weights be balanced, as in Proposition~\ref{c5:rr-W}. Let $\sigma$ be the lower
bound of the weighted differential, and $\mu$ the lower curvature of the softmax,
\[
 B_s^2=\sum_cv_{s,c}\|q_c-p_{sc}\|^2,\qquad
 M_s^2=\sum_cv_{s,c}\|D^2\ell_c\|^2 .
\]
If on admissible segments $\gamma=\mu\sigma^2-B_sM_s>0$, then $DR[u]\leq-\gamma\sum_xw_x\|v_x\|^2$ for the same accessible correction.
Here $B_s$ is the root-mean-square error of the prediction in the class $s$, and $M_s$ is the root-mean-square norm of the second derivative of the reader.
\end{proposition}
\begin{proof}
The conditions and proofs are given in Appendix~\ref{c5:alg-tight-proof}.
\end{proof}

This is a consequence of the exact Hessian of the NLL, and not an assumption of global affinity. Invariance does not automatically yield distinguishability of different classes; the deficit condition (Definition~\ref{c5:s4-7}), based on undertraining (Definition~\ref{c5:undertrained}), must not be replaced by a single positive Bayesian gap.

\subsection{What Can Be Estimated before the Substitution}
\label{c5:budgets}

In Subsection~\ref{c5:measurement} the repeated recognition (Definition~\ref{c5:rho}) was measured by substituting the record. Here it is estimated in advance: from the law of the residual of the recipient (Definition~\ref{c5:s6-1}) and from the properties of the continuation, without carrying out the substitution. First, two quantities are introduced: the difference of the conditional laws of the residual and the nonaffinity of the continuation (Definitions~\ref{c5:omega} and~\ref{c5:x3-omega-D}). Their product bounds the repeated recognition after the record is deleted (Theorem~\ref{c5:r-1-5}). Then estimates are given through the second and third derivatives of the continuation (Propositions~\ref{c5:sk5} and~\ref{c5:m}), a criterion under which no continuation distinguishes the classes (Theorem~\ref{c5:kh}), and an estimate by directions (Proposition~\ref{c5:r-n}). At the end of the subsection the estimates are carried over from class means to individual recipients (Theorem~\ref{c5:p}).

The condition $\mathbb E[R\mid S]=0$ of Definition~\ref{c5:s6-1} equalizes the means but leaves
open the possibility of distinguishing classes by spread. The difference between the elimination
of linear predictability and independence is essential also for methods of
feature erasure~\cite[Theorems~3.1 and~3.4]{p03b-belrose2023},
\cite[Corollary~2]{p03b-simai2026}. Here it is required to estimate what part of
the remaining difference will pass through a specific continuation.

For an admissible segment between physical states we apply the exact transfer from Theorem~\ref{ltint:p00:f09}. For a nonlinear continuation, an estimate for the actual reader (Definition~\ref{p03a:d4}) on the region under consideration is required, and not affinity of this reader.

The residual of the recipient does not change the class means, but its law may depend on the class. To measure how much the conditional laws of the residual differ from the unconditional one, we use a transport distance: it shows by what average distance the values of the residual must be shifted in order to obtain one law from the other. We allow singling out not the whole space of differences~$U$ but only its subspace~$H$; then the whole part of the record outside~$H$ also belongs to the residual.

\begin{definition}[Difference of the laws of the residual]\label{c5:omega}
We allow singling out only a subspace $H\subseteq U$. We put
\begin{align*}
 R_H&=(I-P_H)(Z_A-z_0) &&\text{--- the residual outside the singled-out subspace},\\
 Q_H&=P_H\otimes P_C^0 &&\text{--- projector onto context-varying differences along $H$}.
\end{align*}
Here
\begin{itemize}
 \item $U$~--- the space of centered functions of the value of the lower unit, and $P_C^0$~--- the centering over the context (Definition~\ref{c5:contrasts});
 \item $P_H$~--- the orthogonal projector onto~$H$;
 \item $Z_A$~--- the full state of the early boundary, and $z_0$~--- its mean (Definition~\ref{c5:s6-1}).
\end{itemize}
Let $P_s$ and $P$ denote the law of $R_H$ for $S=s$ and the unconditional law.
For $p=1,2$ we introduce
\begin{align*}
 W_p(P_s,P)&=\min_{(r,r')}\big(\mathbb E\|r-r'\|^p\big)^{1/p} &&\text{--- the distance between the laws},\\
 \overline W_p^2&=\sum_s\pi_s W_p(P_s,P)^2 &&\text{--- the difference of the laws of the residual}.
\end{align*}
Here
\begin{itemize}
 \item the minimum is taken over joint laws of the pair $(r,r')$ with given marginals $P_s$ and~$P$; such joint laws are called \emph{couplings};
 \item $\pi_s$~--- the mass of the class~$s$ (Definition~\ref{c5:target}).
\end{itemize}
This is how the Wasserstein distances are defined~\cite{p03b-panaretos2019}. The quantity $\overline W_p$ is called the \emph{difference of the laws of the residual}.
\end{definition}

The second quantity refers to the continuation of the computation. The affine part of the continuation does not transmit a difference of residual laws with equal means, as will be seen from the proof of Theorem~\ref{c5:r-1-5}. Therefore only the deviation of the continuation from an affine one is measured, and the affine part may depend on the context.

\begin{definition}[Nonaffinity of the continuation]\label{c5:x3-omega-D}
Let $D$ be a convex region that contains $z_0+\operatorname{supp}P$ and on which the continuations are defined. The \emph{nonaffinity} of a family of continuations $G=(G_c)_c$ on~$D$ is the quantity
\[
 \omega_D(G)=\inf_{A_c,b}\left(\mathbb E_\nu
       \operatorname{Lip}_D(G_c-A_c-b)^2\right)^{1/2}.
\]
Here
\begin{itemize}
 \item $G_c$~--- the continuation at the context~$c$, for example the actual continuation $G_{O,c}$ from the early boundary to the group of ports~$O$ (Definition~\ref{c5:rho});
 \item in the infimum, $A_c$ is affine and may depend on the context, while the function $b$ is the same in all contexts;
 \item $\operatorname{Lip}_D(f)$~--- the smallest Lipschitz constant of the map~$f$ on~$D$;
 \item $\mathbb E_\nu$~--- the average over the contexts with weights~$\nu$ (Subsection~\ref{c5:birth}).
\end{itemize}
\end{definition}

\begin{example}
Let the residual be scalar, let two classes have masses $\pi_1=\pi_2=1/2$, let the residual in the first class be zero, and in the second equal to $\pm1$ with equal probability. Both conditional means equal zero. The unconditional law places mass $1/2$ at zero and $1/4$ at each of the points $\pm1$. It is obtained from the first conditional law by transporting mass $1/2$ over distance one, and therefore $W_1(P_1,P)=1/2$. It is obtained from the second law by transporting mass $1/4$ from each of the points $\pm1$ to zero, and therefore also $W_1(P_2,P)=1/2$. Consequently, $\overline W_1=1/2$: the classes differ by the spread of the residual although the means coincide. An affine continuation does not transmit this difference. The continuation $t(c)z^2$ with a centered function of the context~$t$ does transmit it, since the mean of $z^2$ in the first class equals zero and in the second equals one.

If each $G_c$ is affine, then the choice $A_c=G_c$ and $b=0$ gives $\omega_D(G)=0$. For the scalar $G_c(z)=z^2$ on the segment $D=[-1,1]$ the choice $A_c=b=0$ gives $\operatorname{Lip}_D(G_c)=2$, and therefore $\omega_D(G)\le2$.
\end{example}

We delete the record along~$H$, that is, we leave in the state only the mean and the residual~$R_H$. The following theorem shows that the difference of classes that remains in the response after this does not exceed the product of the nonaffinity of the continuation and the difference of the laws of the residual.

\begin{theorem}[Repeated recognition after deletion]\label{c5:r-1-5}
Let $G_c$ be the actual continuation, and let $D$ and $\omega_D(G)$ be as in Definition~\ref{c5:x3-omega-D}.
\begin{enumerate}
 \item The following inequality holds:
 \[
  \rho_H^-:=\|Q_H G_c(z_0+R_H)\|\le\omega_D(G)\overline W_1 .
 \]
 \item If the conditional laws are identical, the left-hand side equals zero for all measurable continuations.
 \item If $G_c=A_c+b$, it equals zero for any residuals of the indicated kind.
\end{enumerate}
Here $\rho_H^-$ is the part of the difference of classes along~$H$ that changes with the context and remains in the response after the $H$-component of the record is deleted.
\end{theorem}
\begin{proof}
\textit{Item~1.} $P_H$ annihilates the affine part, since $P_H R_H=0$.
The part $b$ is annihilated by $P_C^0$. For the remainder $g_c=G_c-A_c-b$
the norm of the projection onto $H$ does not exceed that of the projection onto $U$.
For any coupling the difference of the conditional and the overall means equals
$\mathbb E[g_c(z_0+r)-g_c(z_0+r')]$. Its norm does not exceed
$\operatorname{Lip}_D(g_c)\mathbb E\|r-r'\|$. We minimize over couplings,
square, average over $s,c$ and take the infimum.

\textit{Item~2.} For identical laws the means coincide directly.

\textit{Item~3.} These are the first two steps of the proof of item~1: the affine part is annihilated by $P_H$, and the part~$b$ by the projector~$P_C^0$.
\end{proof}

Substitution of the right-hand side into Lemma~\ref{c5:r0} gives both thresholds of participation
with the corresponding projection. The choice $A_c=b=0$ returns the estimate via
the full sensitivity. The nonaffinity can also be estimated through the second derivative of the continuation.

\begin{lemma}[Nonaffinity under a bounded second derivative]\label{c5:x3-curv}
Let the region~$D$ lie in a ball of radius $r_D$ around
$z_0$, and let the norm of the second derivative of $G_c$ on it be at most $K_c$. Then $\omega_D\le r_D\|K\|_\nu$.
Here $\|K\|_\nu$ is the root-mean-square value, with weights~$\nu$, of the constants~$K_c$.
\end{lemma}
\begin{proof}
We subtract the tangent: in the infimum of Definition~\ref{c5:x3-omega-D} we take the affine map tangent to $G_c$ at the point $z_0$ and $b=0$. Integration of the derivative of the difference along segments gives a Lipschitz constant at most $r_DK_c$. Root-mean-square averaging over the contexts completes the proof.
\end{proof}

Theorem~\ref{c5:r-1-5} refers to the deletion of the record. If the response under substitution of the record of any class is to be estimated, an estimate that does not depend on the record is useful. It is obtained by expanding the continuation to second order around the mean state of the donor class.

\begin{proposition}[Uniform estimate for all values]\label{c5:sk5}
Let $H=U$ and let all states $Z^t(x)$ lie in an open convex region where
$G_c$ is twice continuously differentiable,
$\|D^2G_c(z)[v,v]\|\le K_c\|v\|^2$. Then
\[
 \rho_Y(t)\le\tfrac12\|K\|_\nu(\mathbb E\|R\|^4)^{1/2}
 \quad(t\in T).
\]
Here $Z^t(x)$ and $T$ are the states with the substituted record and the set of variants of the substitution (Definition~\ref{c5:s6-1}), $\rho_Y(t)$ is the repeated recognition at the output (Definition~\ref{c5:rho}), and $\|K\|_\nu$ is as in Lemma~\ref{c5:x3-curv}.
\end{proposition}
\begin{proof}
The mean $z_0+j(t)$ lies in the region by convexity.
We expand $G_c$ around it in the increment $R$. The projection annihilates the constant
and the linear term. The integral remainder has norm at most
$K_c\|R\|^2/2$. We take the root-mean-square norm.
\end{proof}

The following proposition specifies which part of the law of the residual passes through the continuation in second order: it is the class-dependent part of the second moment of the residual.

\begin{proposition}[Which moments are preserved]\label{c5:m}
If on the segments from $z_0$ to $z_0+R_H(x)$ there exist continuous
derivatives up to the third order with $\|D^3G_c\|\le K_{3,c}$, then for
$\Delta_2=P_H(R_H\otimes R_H)$ we have
\begin{align*}
 Q_H G_c(z_0+R_H)&=\tfrac12 P_C^0\big(D^2G_c(z_0)[\Delta_2]\big)+Q_H r_3,\\
 \|r_3(x,c)\|&\le K_{3,c}\|R_H(x)\|^3/6 .
\end{align*}
Here
\begin{itemize}
 \item $\Delta_2$~--- the projection onto $H$ of the tensor square of the residual, that is, the class-dependent part of its second moment;
 \item $r_3$~--- the remainder of the third-order Taylor formula;
 \item $K_{3,c}$~--- the bound on the norm of the third derivative at the context~$c$.
\end{itemize}
\end{proposition}
\begin{proof}
We apply the one-dimensional Taylor formula along each segment. The two lowest-order
terms vanish after $P_H$. The bilinear form at the point $z_0$ is the same
for all $x$, so $P_H$ can be brought under it.
\end{proof}

Let us now determine when the class cannot be recovered from the residual by any continuation. The answer depends on which continuations are admitted: all measurable ones or only polynomial ones of bounded degree.

\begin{theorem}[When no continuation distinguishes the classes]\label{c5:kh}
Let there be at least two contexts of positive mass.
\begin{enumerate}
 \item For $H=U$, the equality
 $\rho_U^-=0$ for all measurable families of continuations is equivalent to independence of
 $R$ and $S$.
 \item For $H=U$ and all polynomial families of degree at most $m$,
 the same equality is equivalent to $P_U(R^{\otimes k})=0$ for $2\le k\le m$.
 \item For an arbitrary $H$, the equality $\rho_H^-=0$ for all measurable families is equivalent to the condition
 \[
  \eta_u(r):=\mathbb E[u(x)\mathbf 1_{\{R_H(x)=r\}}]=0
  \quad\text{for all }u\in H,\ r\in\operatorname{supp}P .
 \]
\end{enumerate}
Here $\eta_u$ is a signed measure on the support of the residual: the mass of each of its points~$r$ weighted by the function of the value~$u$.
\end{theorem}
\begin{proof}
First we prove item~3, then we derive items~1 and~2 from the same argument.

\textit{Item~3.} We choose a centered function $t(c)$ of norm one. We test the family
$t(c)\mathbf 1_{\{z-z_0=r\}}$. Its coefficient along $u$ equals
$t(c)\eta_u(r)$. On a finite support the indicators generate all functions.

\textit{Item~1.} For the full $U$ the conditional means of the indicators are constant precisely under independence.

\textit{Item~2.} For polynomials, the coordinates of tensor powers are taken instead of indicators.
The orders zero and one vanish by the definition of the residual.
\end{proof}

Theorem~\ref{c5:r-1-5} estimates the law of the residual by a single number~$\overline W_1$. A more precise estimate is obtained if the transport of mass is computed separately along each direction of the space~$H$.

\begin{proposition}[Estimate by directions]\label{c5:r-n}
Let $u_i$ form an orthonormal basis of $H$,
and let $d_i$ be the minimal cost of transporting the positive part
of $\eta_{u_i}$ to the negative one with the price $\|r-r'\|$.
\begin{enumerate}
 \item The following inequality holds:
 \[
  \rho_H^-\le\omega_D(G)\left(\sum_i d_i^2\right)^{1/2}.
 \]
 \item In dimension one the supremum over all Lipschitz families
 with $\omega_D\le w$ equals $w d_1$ for $w\ge0$ and a nontrivial context.
 \item For two classes and $H=U$ we have $d_1=\overline W_1$.
\end{enumerate}
Here $\eta_{u_i}$ is the signed measure of Theorem~\ref{c5:kh}, and the transport cost is the smallest average distance $\|r-r'\|$ by which the mass of the positive part must be shifted in order to obtain the negative one.
\end{proposition}
\begin{proof}
\textit{Item~1.} The mass and the first moment of $\eta_{u_i}$ equal zero. After subtracting the same
$A_c,b$, each coefficient is bounded by the product of the Lipschitz constant
and the transport cost. We add the squares over the basis.

\textit{Item~2.} In dimension one
the Kantorovich--Rubinstein duality~\cite[formula~(1.11)]{c5-kr} gives an attaining
potential $\phi$ with constant one. It can be extended by the formula
$\inf_r(\phi(r)+\|z-r\|)$. The family $w t(c)\phi(z-z_0)$ attains
the bound.

\textit{Item~3.} For masses $p,1-p$ the signed measure equals, up to sign,
$\sqrt{p(1-p)}(P_+-P_-)$. Substitution of the mixture $P=pP_++(1-p)P_-$
into the dual formula gives the same factor at $\overline W_1$.
\end{proof}

Attainment in item~2 refers to a class of functions. Installing such a function
in a network requires a separate justification.

The same arguments apply not only to the deletion of the record but also to the substitution of the record of any class: it suffices to move the reference point to the mean state of this class.

\begin{corollary}[Shift of the reference point]\label{c5:sk4-g}
For the full $U$ and $D_t\supset z_0+j(t)+\operatorname{supp}P$
under the same conditions on the region we have
$\rho_O(t)\le\omega_{D_t}(G_O)\overline W_1$.
Here $D_t$ is a convex region on which the continuations are defined, and $G_O=(G_{O,c})_c$ is the actual continuation to the group of ports~$O$.
\end{corollary}
\begin{proof}
We replace $z_0$ by $z_0+j(t)$ in the proof of
Theorem~\ref{c5:r-1-5}. The laws of the residual and the directional costs
remain the same. The projection can be restricted to the ancestors of the observation
when both traces, that is, the runs of the computation together with the values on the boundary (Definition~\ref{ltint:p06:interface}), factor through one and the same set of ports.
\end{proof}

We pass from means over the class to individual recipients. We substitute into the recipient~$x$ the record of the class of an independent donor~$y$ and compare the response with the language target of the donor, without averaging over the class.

\begin{definition}[Substitution error for an individual recipient]\label{c5:x3-eind}
Let $x,y$ be independent prefixes with law~$\mu$: $x$ serves as the recipient and $y$ as the donor. The \emph{natural table of states} is the table $Z_A(x)=z_0+j(S(x))+R(x)$, and the \emph{mixed table of states} is the table $z_0+j(S(y))+R(x)$ (Definition~\ref{c5:natural}). The \emph{substitution error for an individual recipient} is the quantity
\[
 E_{\rm ind}=\|G_c(z_0+j(S(y))+R(x))-f(S(y),c)\|_{L^2(\mu\otimes\mu\otimes\nu)}.
\]
Here
\begin{itemize}
 \item $G_c$~--- the actual continuation to the output at the context~$c$;
 \item $f(s,c)$~--- the language target of the class~$s$ at the context~$c$ (Definition~\ref{c5:target}, the index of the use is dropped);
 \item the norm is taken over the joint law of the recipient, the donor and the context.
\end{itemize}
The error is computed before any averaging over the class.
\end{definition}

If the continuation is close to one affine map on both the natural and the mixed states, the substitution error is the sum of the natural error~$\varepsilon$ (Definition~\ref{c5:contrasts}) and two approximation errors.

\begin{lemma}[Common affine approximation]\label{c5:p05-1-2}
Let $A_c(z)=b_c+L_c(z-z_0)$ be one and the same on both tables of states.
Let $N,M$ bound the norms of $G_c-A_c$ on the natural
and on the mixed tables, respectively. Then $E_{\rm ind}\le\varepsilon+N+M$.
\end{lemma}
\begin{proof}
For an affine approximation the error equals the sum
of $b_c+L_cj(S(x))-f(S(x),c)$ and $L_cR(x)$. These terms are orthogonal
with respect to the conditional mean. Replacing $x$ by an independent $y$ in the first
term preserves orthogonality and both norms. The natural error of
the approximation is at most $\varepsilon+N$. The return to $G_c$ costs at most $M$.
\end{proof}

Admissible $N$ and $M$ can be obtained from bounds on the second derivative if $A_c$ is taken to be the tangent map.

\begin{lemma}[Tangent approximation]\label{c5:x3-tangent}
Let $A_c$ be the tangent to $G_c$ at the point $z_0$, and let $K_{ij}(c)$ bound
the blocks of the second derivative on all necessary segments. We put
$S_i^2=\mathbb E\|Z_{A,i}-z_{0,i}\|^2$, $\mu_0=\min_x\mu(x)$ and
\[
 B_0=\frac{1}{2\sqrt{\mu_0}}\left\|\sum_{i,j}K_{ij}(c)S_iS_j\right\|_\nu .
\]
Here $i,j$ are the numbers of the blocks of the state, and $Z_{A,i}$ and $z_{0,i}$ are the blocks of the state $Z_A$ and of its mean.
\begin{enumerate}
 \item In Lemma~\ref{c5:p05-1-2} the values $N=B_0$, $M=2B_0$ are admissible.
 \item Let the continuation be a sequence of complete operators, that is, of operators between complete live boundaries (Definition~\ref{ltint:p00:boundary}), with bounds on the first and second derivatives $l_k,h_k$. Then the bounds on the first and second derivatives of the composition of the first $k$ operators are
 $L_k=l_kL_{k-1}$, $K_k=h_kL_{k-1}^2+l_kK_{k-1}$ with $L_0=1$, $K_0=0$.
 The bounds are needed also on mixed arguments.
\end{enumerate}
\end{lemma}
\begin{proof}
\textit{Item~1.} The quadratic remainder on the increment $v$ does not exceed
$\sum_{ij}K_{ij}(c)\|v_i\|\|v_j\|/2$. The root-mean-square norm of $v_i$
in both cases equals $S_i$ by orthogonality. The maxima do not exceed
$S_i/\sqrt{\mu_0}$ and $2S_i/\sqrt{\mu_0}$, respectively, since
each term of the decomposition has norm at most $S_i$. Hence the following are admissible:
$N=B_0$, $M=2B_0$.

\textit{Item~2.} This is the chain rule for the first and second derivatives of a composition.
\end{proof}

The following theorem gives three upper estimates of the substitution error for an individual recipient and derives from a small error the distinguishability of the records of different classes.

\begin{theorem}[Substitution for an individual recipient]\label{c5:p}
Let $H=U$, and let $A_c$ and $N,M$ be as in Lemma~\ref{c5:p05-1-2}. We denote
\begin{align*}
 g_c&=G_c-A_c &&\text{--- the deviation of the continuation from the affine approximation},\\
 L(h)&=\|\operatorname{Lip}(h_c)\|_\nu &&\text{--- the root-mean-square Lipschitz constant of the family $h$},
\end{align*}
where the Lipschitz constants are taken on the union of the regions
$z_0+j(s)+\operatorname{conv}\operatorname{supp}P$.
\begin{enumerate}
 \item The following inequality holds:
 \[
  E_{\rm ind}\le\varepsilon+
  \min\{L(G)\overline W_2,\ 2N+L(g)\overline W_2,\ N+M\}.
 \]
 Each term of the minimum is used when its premises hold.
 \item Under independence of $R$ and $S$, $E_{\rm ind}=\varepsilon$ holds.
 \item Let at least two classes be attained and let the upper bound for $E_{\rm ind}$ be strictly less than
 \[
  \min_{s\ne t}\sqrt{\frac{\pi_s\pi_t}{\pi_s+\pi_t}}\,
                \|f(s,\cdot)-f(t,\cdot)\|_\nu.
 \]
 Then $s\mapsto j(s)$ is injective. In particular, for a minimal distance $d>0$ between the signatures $f(s,\cdot)$ the simpler estimate $E_{\rm ind}<d\sqrt{\min_s\pi_s/2}$ suffices.
 \item For a single class injectivity holds without an additional condition.
 \item If on the segments from
 $z_0+R(x)$ to $Z^s(x)$ in the directions $j(s)$ the second derivative
 is bounded in norm by $K_J(c)$, then
 \[
  \rho_Y(\varnothing)\le E_{\rm ind}
        +\tfrac12\|K_J\|_\nu\,\mathbb E\|j(S)\|^2 .
 \]
\end{enumerate}
\end{theorem}
\begin{proof}
\textit{Items~1 and~2.} For $\psi_c(s,r)=\|G_c(z_0+j(s)+r)-f(s,c)\|^2$ both squared errors
are obtained by averaging over $c,s,r$. Under substitution the law of $r$ equals
$P$, in the natural row it equals $P_s$. This gives the equality
under independence. We optimally couple these laws for each $s$.
The triangle inequality in $L^2$ gives the first bound. For $g$ it
gives $M=\|g_c(Z^{S(y)}(x))\|\le N+L(g)\overline W_2$ when the
actual norm is chosen. We apply Lemma~\ref{c5:p05-1-2} in two ways.

\textit{Item~3.} If the records of two different classes $s,t$ coincide, then for each recipient their substituted responses coincide with one profile $g$. The weighted sum of squared distances to the signatures satisfies the identity
\[
\begin{aligned}
 &\pi_s\|g-f(s,\cdot)\|_\nu^2+\pi_t\|g-f(t,\cdot)\|_\nu^2\\
 &=(\pi_s+\pi_t)
 \left\|g-\frac{\pi_s f(s,\cdot)+\pi_t f(t,\cdot)}{\pi_s+\pi_t}\right\|_\nu^2\\
 &\quad+\frac{\pi_s\pi_t}{\pi_s+\pi_t}
      \|f(s,\cdot)-f(t,\cdot)\|_\nu^2.
\end{aligned}
\]
Averaging over recipients and nonnegativity of the remaining contributions give a lower bound for $E_{\rm ind}^2$ that contradicts the condition. Since $\pi_s\pi_t/(\pi_s+\pi_t)\geq\min(\pi_s,\pi_t)/2$, the earlier sufficient threshold is also preserved.

\textit{Item~4.} A map from a one-point set is injective.

\textit{Item~5.} We average the expansion in $j(s)$ over the donor.
The linear term vanishes, since $\mathbb E j(S)=0$. The mean target of the donor
after $Q$ equals zero, and the mean error has norm at most $E_{\rm ind}$.
There remains the indicated Taylor remainder.
\end{proof}

If $\operatorname{supp}P_s=\operatorname{supp}P$ for all $s$, every
mixture can be found among the natural rows of the same class. This gives
admissibility of the mixture, but for deletion with $j(\varnothing)=0$ a check
may still be required. Even when two nonzero root-mean-square
errors are equal, individual responses may differ.

\subsection{The Price of Reading and the Possibility of Exchange}
\label{c5:exchange}

This subsection introduces the price of reading (Definition~\ref{c5:price}) and shows that a small price forces the response to follow the record (Theorem~\ref{c5:t164}, Corollary~\ref{c5:t163}, Proposition~\ref{c5:double} and Lemma~\ref{p07:t06a}). Then the cost minimum is defined (Definition~\ref{c5:t161}), and conditions are given under which a configuration with minimal costs is obliged to use the record (Theorem~\ref{c5:t167} and Corollary~\ref{p07:t06b}). At the end the same estimate is carried over to the price of the joint response and to dependent donors (Theorem~\ref{c5:alg-I4} and Proposition~\ref{c5:alg-I11}).

One and the same response may require different sensitivity to the record and
to the residual. We measure them on a common region where each argument can be
varied independently. This price depends on the partition into arguments,
on the norms and on the region. The number of operations or attention heads does not determine it.

\begin{definition}[Price on a complete live boundary]\label{c5:price}
Let the continuation read the ports~$e$ (Definition~\ref{c5:events}) of a complete live boundary (Definition~\ref{ltint:p00:boundary}). For $H\subseteq U$ we decompose each port $e$ into the sum
$z_{0,e}+J_e+R_e$, where $J_e=P_H Z_e$ and $R_e$ is centered and
orthogonal to $H$. Let $L_e^J,L_e^R$ bound the sensitivity
of the reader (Definition~\ref{p03a:d4}) in the norm $L^2(\nu)$ to the replacement of one argument with all the
others fixed; the arguments vary independently, each record among the natural records of its port and zero, and each residual among the natural residuals of its port. We count by an unchanged rule
\begin{align*}
 b&=\sum_e L_e^J\|J_e\|_\mu &&\text{--- the cost of reading the record},\\
 B&=\sum_e L_e^R\|R_e\|_\mu &&\text{--- the cost of the residual},\\
 \mathcal C&=b+B &&\text{--- the price}.
\end{align*}
Here
\begin{itemize}
 \item $Z_e$~--- the state of the port~$e$, and $z_{0,e}$~--- its mean;
 \item $J_e$~--- the record at the port~$e$, that is, the part of its state along~$H$;
 \item $R_e$~--- the residual of the port~$e$;
 \item $\|\cdot\|_\mu$~--- the root-mean-square norm over the prefixes with weights~$\mu$.
\end{itemize}
A physical repetition of a message is counted through a previously declared
group of consistent arguments. For this subsection $Q=Q_H$ (Definition~\ref{c5:omega}),
$a=\|QY\|>0$, and $Y^-$ is the response when all $J_e=0$.
\end{definition}

The price $\mathcal C$ serves as a measure of the cost of execution, which differs from the cost of acquisition (Definition~\ref{c5:learning-cost}).

\begin{example}
If the continuation does not change under replacement of the residuals, one can take all $L_e^R=0$. Then $B=0$ and $\mathcal C=b$. If, on the other hand, the continuation does not change under replacement of the records, one can take all $L_e^J=0$. Then $b=0$, and the response $Y$ coincides with $Y^-$.
\end{example}

For a response to distinguish the classes without following the record, the residual itself must carry information about the class. But the residual is orthogonal to the space~$H$. The following theorem shows that after the record is deleted the residual transmits the difference of classes with at most the share~$\alpha$ of its price.

\begin{theorem}[Price of the residual path]\label{c5:t164}
Let $h=(h_1,\ldots,h_r)$ be an orthonormal basis of $H$, written
as a column of values. We put
\[
 k(x,x')=h(x)^\top h(x'),\quad
 M=\max\{0,\max_{x\ne x'} k(x,x')\},\quad
 \alpha=\sqrt{M/(1+M)} .
\]
Here
\begin{itemize}
 \item $k$~--- the kernel of the orthogonal projector onto $H$ with respect to $\mu$;
 \item $M$~--- the nonnegative part of the largest value of this kernel off the diagonal;
 \item $\alpha$~--- the coefficient with which the cost of the residual enters the estimate of the response after the record is deleted.
\end{itemize}
\begin{enumerate}
 \item We have $0\le\alpha<1$ and
 \begin{align*}
  \|QY^-\|&\le\alpha B,& a&\le b+\alpha B,\\
  \mathcal C&\ge a+(1-\alpha)B,&
  j_Y&\ge\frac{a-\alpha\mathcal C}{1-\alpha}.
 \end{align*}
 \item For the full $U$ the kernel equals
 $\mathbf 1_{\{S(x)=S(x')\}}/\pi_{S(x)}-1$.
 The minimal mass in the formula $\alpha=\sqrt{1-\pi_{\min}}$
 is taken only over classes with two or more rows. If there are none,
 $\alpha=0$.
\end{enumerate}
\end{theorem}
\begin{proof}
\textit{Item~1.} Consider $g(x)=Y^-(x,\cdot)$. For $B=0$ the function $g$ is constant
in $x$. Otherwise, for $b_e=L_e^R\|R_e\|_\mu>0$ we form in the direct sum
$D_e(x)=L_e^R\sqrt{B/b_e}\,R_e(x)$. Zero terms do not affect
the differences. Then $P_HD=0$ and $\mathbb E\|D\|^2=B^2$.
Replacing the arguments successively and applying the weighted Cauchy--Schwarz
inequality, we obtain
\[
 s(x,x')=\|D(x)-D(x')\|^2-\|g(x)-g(x')\|^2\ge0 .
\]
We multiply by the kernel and average over independent rows. The terms with the square
of one row vanish by centeredness of $h_i$, and $s(x,x)=0$. Hence
\[
 2\|P_H g\|^2=\mathbb E[ks]\le M\mathbb E s
   =2M(B^2-\operatorname{Var}g)\le2M(B^2-\|P_Hg\|^2).
\]
After projection over the contexts we obtain the first estimate. The return of the records
costs at most $b$ by the triangle inequality. It remains to substitute
$B\le(\mathcal C-a)/(1-\alpha)$ into $j_Y\ge a-\alpha B$.

\textit{Item~2.} The formula for the full kernel follows from conditional averaging. Off the diagonal the kernel equals $1/\pi_s-1$ for two rows of one class~$s$ and $-1$ for rows of different classes, which gives the formula for~$\alpha$.
\end{proof}

The estimate is strengthened if the residual consists of functions of two independent groups of roles (Definition~\ref{p01:d27}), each of which separately carries no information about the value.

\begin{corollary}[Two independent roles]\label{c5:t163}
Let the residual decompose into functions of two independent roles with prices
$b_1,b_2$, let each function of one role be orthogonal to $H$, and let
zeroing out each group be admissible. Then
$\mathcal C\ge a+\max(b_1,b_2)$ and $j_Y\ge2a-\mathcal C$.
Sufficient strict thresholds for $j_Y>0$ and $j_Y>a/2$ are
$2a$ and $3a/2$, respectively.
\end{corollary}
\begin{proof}
After deletion of the record and of any one role there remains a table of zero
projection. Therefore $\|QY^-\|\le\min(b_1,b_2)$.
We use $a\le b+\min(b_1,b_2)$ and Lemma~\ref{c5:r0}.
\end{proof}

The following proposition collects the estimates that the price gives simultaneously for both ways of obtaining a response: following the record and repeated recognition.

\begin{proposition}[Simultaneous payment for two ways of reading]\label{c5:double}
Let $H=U$. For one and the same continuation the following estimates hold.
\begin{enumerate}
\item\label{c5:sk4-a} Under independence of $R$ from $S$, for each $t$
and each observable group $O$ we have $\rho_O(t)=0$.
\item\label{c5:sk4-b} For any $t$ we have $\rho_Y(t)\le\alpha B$ and
$\|QY-Q\widetilde{\mathcal V}_Y\|\le\sigma B$, where
$\sigma=\min(2,\alpha\sqrt{n-1})$.
\item\label{c5:sk4-cd} We have $a_Y^{\rm val}\le b$ and, for $\alpha>0$,
\[
 \mathcal C\ge\max(a_Y^{\rm val},a-\rho_Y(\varnothing))
              +\rho_Y^{\max}/\alpha .
\]
\item\label{c5:sk4-ef} For $D=(\mathcal C-a)/(1-\alpha)$ we have
$B\le D$, $\rho_Y^{\max}\le\alpha D$, $a_Y^{\rm val}\ge a-\sigma D$.
For $\mathcal C=a$ all quantities of repeated recognition at the output are zero.
\end{enumerate}
\end{proposition}
\begin{proof}
\textit{Item~1.} We average under one and the same law of the residual.

\textit{Item~2.} We repeat the proof of Theorem~\ref{c5:t164} for
fixed $j(t)$. We obtain $\widehat\rho_Y\le\alpha\sqrt{n-1}B$.
The other bound follows from comparing a recipient of the class $s$ with an independent
recipient for the same record. The norm of the difference after averaging over the class
does not exceed the sum of the norms of two residual contributions, each at most $B$.

\textit{Item~3.} We compare $\mathcal V_Y(s)$ and $\mathcal V_Y(s')$ for common
recipients. The variance identity for independent $s,s'$ gives
$\sqrt{\operatorname{Var}_s\mathcal V_Y}\le\sum_eL_e^J\|J_e\|_\mu=b$.
Moreover, $b\ge\|Y-Y^-\|\ge a-\rho_Y(\varnothing)$.
We add the lower bounds for $b,B$.

\textit{Item~4.} It follows from
Theorem~\ref{c5:t164} and the second item.
\end{proof}

We now compare the substitution of the record of a donor with the natural response of the donor itself. Only the residuals differ, and therefore the difference of the responses is bounded by the cost of the residual.

\begin{lemma}[Comparison with a natural donor]\label{p07:t06a}
We transfer all $J_e(y)$ of the donor row $y$ with the residuals of the recipient $x$.
Let $E_{xy}$ be the norm over contexts of the difference between the obtained response and the
natural one $Y(y,\cdot)$.
\begin{enumerate}
 \item For a compatible pair $(x,y)$, that is, a pair for which the obtained state and all intermediate states arising when the residuals are replaced one at a time, in any order, are admissible,
 \[
  E_{xy}\le\sum_eL_e^R\|R_e(x)-R_e(y)\|
         \le\sqrt{\mu(x)^{-1}+\mu(y)^{-1}}\,B.
 \]
 \item For independent rows of the full admissible product, that is, when all pairs of rows are admissible,
 \[
  \|E_{xy}\|_{\mu\otimes\mu}\le\sqrt2 B
         \le\sqrt2(\mathcal C-a)/(1-\alpha).
 \]
\end{enumerate}
\end{lemma}
\begin{proof}
Only the residuals differ.

\textit{Item~1.} We use replacement one argument at a time. If $x\ne y$, the weighted Cauchy--Schwarz inequality for two terms gives
\[
 \|R_e(x)-R_e(y)\|\leq
 \sqrt{\mu(x)^{-1}+\mu(y)^{-1}}\,\|R_e\|_\mu.
\]
Here the sum of two weighted squared norms does not exceed the full sum over rows. We add over ports with weights $L_e^R$. For $x=y$ the deviation equals zero.

\textit{Item~2.} The squared norm of the difference of two independent centered copies on average
equals twice the variance. We add the norms and apply
Theorem~\ref{c5:t164}.
\end{proof}

Until now the responses of a single network were compared. To conclude which price
is obligatory at an optimum, one must establish the existence of another admissible
network with the same acquired functions.

\begin{definition}[Cost minimum]\label{c5:t161}
We fix a class of admissible configurations, a set of exactly preserved functions,
a price rule and the remaining resources. We say that a configuration \emph{attains the cost minimum} if, within this class, while preserving the functions and without
increasing the remaining resources, its price cannot be strictly reduced.
The price includes the connection to a ready-made record and the necessary changes
of the computation. Equality of prices admits both solutions.
\end{definition}

To prove that the cost minimum requires a certain price, one must compare all ways of computing the preserved functions. Each \emph{requirement} is a function that must be preserved, and a weight is assigned to it. Each \emph{paid alternative} is a way of computing, with a price, that fulfills some of the requirements. A \emph{complete cover} is a set of alternatives that fulfills every requirement at least once. The following lemma gives a lower bound on the price of any complete cover.

\begin{lemma}[Comparison of complete ways of computing]\label{c5:t162}
Let each requirement $i$ have weight $w_i\ge0$. If for each
paid alternative $e$ the sum of the weights of the requirements it covers
does not exceed its price, then any complete cover costs at least $\sum_i w_i$.
\end{lemma}
\begin{proof}
We add the inequalities over the alternatives used. Each requirement
is counted at least once. A common path serving several requirements
must be in the list as one of the alternatives. Otherwise the estimate does not cover
all competing computations.
\end{proof}

A record can be read linearly only if the variable residual does not mix its directions. The following proposition gives the exact condition.

\begin{proposition}[Linear accessibility of the record]\label{c5:t165}
Let a port transmit $Dh+R$, where the variable residual lies in $U_R$.
We denote by $\pi$ the quotient map by $U_R$. Here $h$ is the value of $r$ coordinates that must be read, $D$ is the linear map of the record, and $A$ is the required linear reading.
\begin{enumerate}
 \item A linear reader
 returning $Ah$ on the whole product of arguments exists exactly
 when $\ker(\pi D)\subseteq\ker A$.
 \item For reading all $r$ directions
 it is required that $\operatorname{rank}(\pi D)=r$.
\end{enumerate}
\end{proposition}
\begin{proof}
\textit{Item~1.} The reader sends $U_R$ to zero. The rule $\pi Dh\mapsto Ah$ on the quotient
is well defined exactly under the indicated inclusion and extends by a basis.

\textit{Item~2.} For reading all $r$ directions the map $A$ is injective, and the inclusion of item~1 gives $\ker(\pi D)=0$.
\end{proof}

\begin{remark}[Nonlinear reader, separate record and copying]
Even a nonlinear reader will not separate coinciding inputs if the corresponding
small shifts along the kernel and compensating residuals are admissible.
For simultaneous linear recovery of both arguments the dimension
is at least $r+\dim U_R$. For a separate record $(R,Kh)$ with injective $K$
the former state is recovered by the formula $z_0+R+DK^\dagger Kh$,
where $K^\dagger$ is a left inverse. Zero in place of $Kh$ recovers
the removed footprint. When a copy $\lambda Kh$ is added to the old record
$Dh$, the square of the scale of the combined signal equals
$\|D\|_{\rm HS}^2+\lambda^2\|K\|_{\rm HS}^2$. Division at reading by
$\lambda>0$ leaves the term $\|D\|_{\rm HS}^2/\lambda^2$.
A single copying does not prove a reduction of cost.
\end{remark}

Function-preserving transformations of a network are introduced
in~\cite[Sects.~2.2 and~2.3]{c5-chen-net2net}. Function-preserving
widenings of transformer channels are studied
in~\cite[Theorems~3.2 and~3.3]{c5-gesmundo}. In the following proposition
the channel size is fixed. A new record can be added to an already working channel without violating the previous readings if the matrix of these readings has a sufficiently large kernel.

\begin{proposition}[Free coordinates of an actual channel]\label{c5:t166}
We assemble into a single matrix $O$ all old linear outputs and direct readings
of the group of attention values. Let $\dim\ker O\ge r$ and let $P$ project
onto this kernel. Then one can write $Kh$ while preserving these readings
by means of $v'=(I-P)v+EKh$, where the columns of $E$ are orthonormal in $\ker O$.
Here $v$ is the former vector of values, and $v'$ is the new one.
\end{proposition}
\begin{proof}
We have $Ov'=Ov$ and $E^\top v'=Kh$. With unchanged queries, keys,
mask and other arguments, linear summation with the same weights
preserves the old attention contributions. For the realization of a table $T$ by a linear
map of the table of input columns $X$ it is necessary and sufficient that
$\ker X\subseteq\ker T$, by the same argument about factorization.
Under joint normalization the earlier regions,
sensitivities and values of all remaining readings are additionally verified.
\end{proof}

We can now state when the cost minimum forces a positive participation of the record. For this it suffices that the profile admit the installation of a new record at a price less than~$a/\alpha$.

\begin{theorem}[Sufficient reserve for positive participation]\label{c5:t167}
Let it be required to preserve exactly the table $T_0(c)+A_ch(x)$, where
$\mathbb E_\nu A_c=0$. We assemble the matrix $A$ from the rows of the blocks
$\sqrt{\nu(c)}A_c$ and for $\tau>0$ put
\[
 K=(A^\top A+\tau^2I)^{1/2},\qquad D=AK^{-1}.
\]
Here $K$ is the matrix of the new record, $D$ is the contracting reader of this record, $\tau$ is a parameter, and $r$ is the dimension of~$H$.
Let the coefficient $\alpha$ of Theorem~\ref{c5:t164} be positive and let, for at least
one $\tau>0$ with $\tau^2r<a^2(\alpha^{-2}-1)$, the profile (Definition~\ref{ltint:p00:f01}) permit
installing an injective record $Kh$ and a contracting reader $D$ with $DK=A$,
preserving the former functions and the remaining resources at a new price not above
$\|Kh\|_\mu$.
\begin{enumerate}
 \item Then for a configuration that minimizes the costs (Definition~\ref{c5:t161}), $j_Y>0$.
 \item For $\alpha=0$ the same conclusion holds without the assumption of installation.
\end{enumerate}
\end{theorem}
\begin{proof}
\textit{Item~1.} By orthonormality, $\|A\|_{\rm HS}^2=a^2$.
We have $D^\top D\preceq I$, $DK=A$ and $\|Kh\|_\mu^2=a^2+\tau^2r$.
For the chosen $\tau$ the admissible price is therefore strictly less than $a/\alpha$.
For $j_Y\le0$, Theorem~\ref{c5:t164} would require of the original
configuration $\mathcal C\ge a/\alpha$, contradicting the cost minimum.
One such competitor is sufficient for the sign.

\textit{Item~2.} For $\alpha=0$
we obtain $j_Y=a$ immediately, without installation.
\end{proof}

If competitors are arbitrarily close in price to the lower bound~$a$, the cost minimum requires an exact substitution.

\begin{corollary}[Exact substitution at the cost minimum]\label{p07:t06b}
Let a configuration minimize cost and let, for each $\eta>0$, in the same
class an exact competitor of the same kind as in
Theorem~\ref{c5:t167} be admissible: it preserves the former functions and the remaining resources
and has price not above $a+\eta$. Then $\mathcal C=a$, $B=0$ and for each
compatible substitution exactly the natural response of the donor is obtained.
\end{corollary}
\begin{proof}
For $\mathcal C>a$ we take $\eta=(\mathcal C-a)/2$. The competitor for this
tolerance gives a strict improvement, contradicting the cost minimum. The converse estimate and $B=0$ are given by Theorem~\ref{c5:t164},
and the equality of the responses by Lemma~\ref{p07:t06a}. In the preceding construction
it suffices that an arbitrarily small $\tau>0$ can be taken.
\end{proof}

For a strict inequality of prices it is sometimes sufficient to approximate a chain of
operators together with the derivatives. The conditions of such a transfer are proved
in Appendix~\ref{c5:chain-appendix}. Even equality of derivatives admits a small
constant shift of the outputs. Therefore the preservation of functions in the last two
statements requires its own verification.

\paragraph{Price of the joint response.}
Definition~\ref{c5:price} requires changing each argument separately with the others fixed. If such replacements are physically inaccessible, the price can be defined by pairwise comparisons of the response of the whole continuation.

\begin{definition}[Price of the joint response]\label{c5:x3-joint-price}
We consider a complete actual state $Z=z_0+J+R$ on a
finite natural catalog (Definition~\ref{c4:r-realizations}) with normalized measure $\mu(x)>0$, where $z_0=\mathbb E_\mu Z$,
$J=P_HZ$, $\mathbb E_\mu R=0$, $P_HR=0$ for the centered
semantic contrasts $H$~--- the subspace of centered functions of an independently given joint meaning $S$. Let $G(j,r)$ be the complete
response to an admissible input $z_0+j+r$, $Y=G(J,R)$.
Suppose that the neutral response $Y^-=G(0,R)$ is admissible and that pairwise bounds
of the whole response have been proved,
\[
 \|Y(x)-Y^-(x)\|\leq L_J\|J(x)\|,\qquad
 \|G(j,r)-G(j,r')\|\leq L_R\|r-r'\|
\]
on all necessary comparisons, including all pairs of neutral responses $G(0,R(x)),G(0,R(y))$. We define by the former rule
\begin{align*}
 b&=L_J\|J\|_\mu &&\text{--- the cost of reading the record},\\
 B&=L_R\|R\|_\mu &&\text{--- the cost of the residual},\\
 \mathcal C&=b+B &&\text{--- the price},\\
 a&=\|QY\| &&\text{--- the projection of the response},
\end{align*}
where $Q$ is the semantic and contextual orthogonal projection.
\end{definition}

Hence $J(x)=j(S(x))$. This is a projection of the table, not a hypothesis
about an invariant physical representation.
A full rectangle of all physical combinations is not required.
The grouping and the metric are fixed when prices are compared.

\begin{theorem}[Joint economic gap]\label{c5:alg-I4}
For an orthonormal basis $h_j$ of the space $H$ we put
$k(x,y)=\sum_jh_j(x)h_j(y)$,
$M=\max(0,\max_{x\ne y}k(x,y))$ (in the absence of pairs $M=0$),
$\alpha=\sqrt{M/(1+M)}$. Then
\[
 \|QY^-\|\leq\alpha B,\qquad
 \mathcal C\geq a+(1-\alpha)B,\qquad
 B\leq\frac{\mathcal C-a}{1-\alpha}.
\]
\end{theorem}
\begin{proof}
This is the joint form of the estimate of Theorem~\ref{c5:t164}; the proof is
given in Appendix~\ref{c5:alg-price-proof}.
\end{proof}

If neutral deletion is unavailable, it is replaced by the mean over the substituted records of all classes.

\begin{proposition}[Comparison budget without neutral deletion]\label{c5:x3-aux}
Let neutral deletion be unavailable, but for all necessary
$J=j(t)$ and $R(x)$ let joint natural comparisons be available with
pairwise bounds $\|G(j(x),R(x))-G(j(t),R(x))\|\leq L_J\|j(x)-j(t)\|$
and $\|G(j(t),R(x))-G(j(t),R(x'))\|\leq L_R\|R(x)-R(x')\|$. Let $t$ be chosen independently by the natural statistical law, and let
$g(x)=\mathbb E_tG(j(t),R(x))$ be the analytical mean.
\begin{enumerate}
 \item The estimates $\|Qg\|\leq\alpha B$ and $\|Y-g\|\leq\sqrt2 b$ hold.
 \item We have $B\leq(\sqrt2 b+B-a)/(1-\alpha)$.
\end{enumerate}
\end{proposition}
\begin{proof}
The proof is given in Appendix~\ref{c5:alg-price-proof}.
\end{proof}

This is an auxiliary comparison budget, and not a new definition of price.

If donors and recipients are coupled rather than chosen independently, the sum of pairwise differences of residuals is estimated by the spectral constant of the measure of pairs.

\begin{proposition}[Spectral budget of dependent donors]\label{c5:alg-I11}
For a previously fixed nonnegative measure of pairs $\lambda_{xy}$ on the same finite catalog we define $D_\mu=\operatorname{diag}(\mu(x))$ and
\[
 L_\lambda=\operatorname{diag}(\lambda\mathbf1+\lambda^*\mathbf1)
             -(\lambda+\lambda^*),\qquad
 \widetilde L_\lambda=D_\mu^{-1/2}L_\lambda D_\mu^{-1/2}.
\]
Let $P_\perp$ project the weighted rows onto the complement
of the constant and the semantic space $H$,
$\kappa=\|P_\perp\widetilde L_\lambda P_\perp\|_{\rm op}$.
Here
\begin{itemize}
 \item $\lambda_{xy}$~--- the weight of the pair in which $x$ serves as the recipient and $y$ as the donor;
 \item $L_\lambda$~--- the Laplacian of the graph of pairs with weights $\lambda$, and $\widetilde L_\lambda$~--- the same in weighted coordinates;
 \item $\kappa$~--- the spectral constant of the measure of pairs;
 \item $B_{\rm act}$~--- the sum, weighted by the measure $\lambda$, of the squared differences of the actual responses $G(J(y),R(x))$ and $G(J(y),R(y))$, as in Theorem~\ref{c4:alg-E11}.
\end{itemize}
\begin{enumerate}
 \item The following inequality holds:
 \[
  \sum_{xy}\lambda_{xy}\|R(x)-R(y)\|^2\leq\kappa\|R\|_\mu^2 .
 \]
 \item For the actual comparisons $G(J(y),R(x))$ and $G(J(y),R(y))$
 it follows that
 \begin{equation}\label{c5:alg-I11-eq}
  B_{\rm act}\leq\kappa B^2\leq
  \kappa\left(\frac{\mathcal C-a}{1-\alpha}\right)^2 .
 \end{equation}
\end{enumerate}
\end{proposition}
\begin{proof}
The first equality of the quadratic form is obtained by expanding the square; the details are given in Appendix~\ref{c5:alg-price-proof}.
\end{proof}

The constant is exact on the residual linear space,
and is not necessarily attainable by a network. For independent natural
pairs $\kappa=2$ on a nonzero residual space.

The same estimate carries over to the physical assembly of a state from several donors.

\begin{proposition}[Assembly from several donors]\label{c5:x3-assembly}
Suppose that in a physical assembly of several donors from once-counted
coordinate blocks $e$ the joint coherent value is consistent,
$Z_e^h=z_{0,e}+J_e(y(h))+R_e(x_e(h))$. Here $h$ is the number of the assembly with weight $\mu_h$, $y(h)$ is the donor of the record, and $x_e(h)$ is the recipient whose residual stands in the block~$e$.
\begin{enumerate}
 \item For the direct sum of metrics
 and pairwise sensitivity of the whole reader, the estimates of Proposition~\ref{c5:alg-I11} hold with
 $\kappa=\max_e\kappa_\perp(\lambda^e)$,
 $\lambda^e_{xy}=\sum_{h:x_e(h)=x,y(h)=y}\mu_h$, where $\kappa_\perp(\lambda^e)$ is the spectral constant of the measure of pairs~$\lambda^e$.
 \item For an arbitrary admissible assembly and an admissible intermediate
 agreement we denote
 $M_h=\|G(J^h,R^h)-G(J(y(h)),R^h)\|$. Then
 \begin{equation}\label{c5:alg-I16}
  \sqrt{B_{\rm act}}\leq
  (\sum_h\mu_hM_h^2)^{1/2}+\sqrt\kappa B .
 \end{equation}
\end{enumerate}
\end{proposition}
\begin{proof}
The proof is given in Appendix~\ref{c5:alg-price-proof}.
\end{proof}

In the absence of an intermediate admissible input, a direct
bound on the full response is needed, and not a fictitious substitution. Common addresses
receive one consistent value; the dependence of the donors is not
discarded. Neither the gap $\mathcal C-a$ nor its smallness follows
from the stopping of ordinary gradient descent (GD). Only the previously established conditions
of actual exchange yield a conclusion about the cost minimum.

\subsection{What Remains Unknown under an Exact Prediction}
\label{c5:limits}

This subsection shows that an exact prediction does not determine the way in which the record is read. First, two configurations with one law and opposite signs of participation are constructed (Theorem~\ref{c5:t153}). Then we find out what deletions, scalings and arbitrary real interventions distinguish (Proposition~\ref{c5:t155}), and how to find the smallest group of ports with positive participation (Lemma~\ref{c5:x3-mobius}). At the end of the subsection we consider what of the acquired is preserved along the actual training and when the natural table observes all functions.

A reader may distinguish two classes on all natural texts
and respond to the deletion of the record in the manner opposite to the expected one.
We describe the conditions under which this ambiguity persists even
when all weights are trained. The following theorem gives an example: both configurations exactly reproduce the law of the language, but deletion of the record weakens the natural difference at the output in one of them and strengthens it in the other.

\begin{theorem}[Two signs for one law]\label{c5:t153}
Let a finite table of natural prefixes with positive
weights, a positive law of the next symbol and an embedding of the observed
upper rows into this table be fixed. Let $H$ be orthogonal to the initial functions
of individual positions, $r=\dim H$, and let the lower prefixes on the reading paths have
one length and a single marked position. The following conditions are required.
\begin{enumerate}
\item In one causal profile the following are available: a separating code of prefixes, a record
of $r$ coordinates of the value, interpolation on a finite union of natural
and modified nodes, and a free linear output head with a reserve for
the indicators of all natural rows. The exact construction and the requirements
on the nodes are given in Appendix~\ref{c5:witness}.
\item In the notation of Theorem~\ref{c5:t164}, let $T$ be the table
of natural logits, $Y_*$ its linear observation on the upper rows,
$a_*=\|Q_HY_*\|>0$. There exists a consistent correction of the logits
with observed projection $Q_HY_*$, zero on the coinciding nodes,
in particular where $h(x)=0$.
\end{enumerate}
Then in one profile there exist two configurations with the following properties.
\begin{enumerate}
\item They have the same lower
weights, one natural law and full rank $r$ of the map
$u\mapsto\mathbb E[u Z_A]$ on $H$.
\item On the common marked boundary (Definition~\ref{c5:s6-1})
$j_+=a_*$ and $j_-=-a_*$.
\item Both configurations are global minima
of the cross-entropy, that is, of the risk of Definition~\ref{c5:s4-1-2}.
\item Near each of them there is an open region of starts
from which the gradient flow and descent with a sufficiently small constant
positive step converge to exact solutions of the corresponding sign.
\end{enumerate}
\end{theorem}
\begin{proof}
The construction and the convergence are proved in Appendix~\ref{c5:witness}.
The essence of the difference is already visible from the projections. We assign at the modified nodes
the natural logits with the correction subtracted or added, respectively. Then
$Q_HY_+^-=0$, $Q_HY_-^-=2Q_HY_*$. Substitution into the definition of $j$
gives both signs. On the natural nodes $T=\log p_*$ is given up to
a row constant, and therefore the excess of the risk is a sum of zero
Kullback--Leibler divergences.
\end{proof}

Positivity of the target law is needed for the exact assignment of finite
logits. Smoothing a law with zeros gives an approximation to the infimum.
Under approximate realization of interventions the strict signs are preserved
by continuity, while equalities with $\pm a_*$ require exact realization.
It does not follow from the theorem that every profile possesses such a reserve.

The general principle by which observationally equivalent causal models
may respond differently to an intervention is formulated
in~\cite[Theorem~1 and Proposition~5]{c5-khanzadeh}. Theorem~\ref{c5:t153}
gives such an example for a transformer: both configurations are
global minima of the cross-entropy, and for each sign there is an
open region of starts from which gradient descent converges
to exact solutions of this sign. Components that in the original model
counteract the signal and weaken this counteraction after its
deletion are experimentally
described in~\cite[Sect.~4 and Appendix~O]{c5-ahmad}. In our example
the negative sign $j_-$ means that deletion increases the projection
of the response in the natural direction.

Which hypotheses about the mechanism a family of interventions (Definition~\ref{ltint:p00:f11}) distinguishes
is determined by the set of states reachable by it. In~\cite[Definition~1
and Sect.~2]{p03b-kadu2026} indistinguishable hypotheses are described by the kernel of the restriction
of the class of hypotheses to this set. The following proposition finds
the reachable sets of three families of interventions for a single row.

\begin{proposition}[Detection of dependence]\label{c5:t155}
Let $D$ be the space of initial functions with the constant, and let $B$ be
the linear span of the projections of the coordinates of the state $Z$ onto $D^\perp$.
We fix a row $x$ and denote
\begin{align*}
 e_x&=\mathbf 1_{\{x\}}/\mu(x) &&\text{--- the representative of the computation in this row},\\
 b&=P_Be_x &&\text{--- its projection onto $B$},\\
 Ju&=\mathbb E[Zu] &&\text{--- the response of the state to a function of the prefix $u$}.
\end{align*}
Here
\begin{itemize}
 \item $D$~--- the space of functions of the prefix that specify the initial ports (Definition~\ref{c5:events}), together with the constant;
 \item $Z$~--- the state of the boundary under consideration as a function of the prefix.
\end{itemize}
For $b\ne0$ the three families of changes of the state $Z(x)-Jv$ have different
possibilities.
\begin{enumerate}
\item Deletions of all subspaces $U'\subseteq B$ give the sphere
$\langle v,b\rangle=\|v\|^2$.
\item Scalings $0\le t\le1$ along all unit $f\in B$ give the
closed ball $\langle v,b\rangle\ge\|v\|^2$.
\item Real scalings give a dense set in $B$.
If the continuation is defined and continuous on the whole of $Z(x)+J(B)$,
coincidence of the responses with the original one under all such interventions
is equivalent to constancy on this set.
\end{enumerate}
\end{proposition}
\begin{proof}
If $Ju=0$ for $u\in B$, then $u$ is orthogonal to the generators of $B$,
hence $u=0$.

\textit{Item~1.} Deletion gives $v=P_{U'}b$, whence the equation of the sphere.
Conversely, for a nonzero point of the sphere it suffices to take its line,
and for zero the zero subspace. In dimension one these are both points.

\textit{Item~2.} Scaling gives $v=(1-t)\langle f,b\rangle f$. Within limits from zero
to one the condition of the ball follows. For a nonzero point of the ball
we take $f=v/\|v\|$ and $1-t=\|v\|^2/\langle v,b\rangle$. For $v=0$
we take $t=1$.

\textit{Item~3.} The same formula for arbitrary $t$ covers all
$\langle v,b\rangle\ne0$. The remaining points are approximated by $v+b/n$.
Continuity completes the proof of the third item.
\end{proof}

For $b=0$ all changes of the given row are trivial. On the sphere of deletions alone
the function $\|v\|^2-\langle v,b\rangle$ equals zero, although at the center of the
ball for $b\ne0$ it is nonzero. Constancy on the ball extends
to a connected open region under real analyticity on it.
For a continuous response and all real scalings one can choose in advance
a countable dense family of directions and scales.

If participation is detected for a group of ports, it is natural to look for the smallest group to which it belongs and to decompose the participation of the group into contributions of interactions of its subgroups.

\begin{lemma}[Minimal group of ports and decomposition into interactions]\label{c5:x3-mobius}
Let a number $j(I)$, for example the participation of this subgroup, be assigned to each subgroup $I$ of a finite group of ports.
\begin{enumerate}
 \item If for a finite group of ports $j$ is positive and for the empty group it is
 zero, there exists a minimal-by-inclusion subgroup among the positive ones.
 It may include several ports.
 \item For the table $j(I)$ over all subsets the exact
 decomposition into interactions is given by the coefficients
 \[
  d(J)=\sum_{I\subseteq J}(-1)^{|J|-|I|}j(I),\qquad
  j(I)=\sum_{J\subseteq I}d(J).
 \]
\end{enumerate}
\end{lemma}
\begin{proof}
\textit{Item~1.} It suffices to take one of the positive subgroups of least cardinality.

\textit{Item~2.} After substitution all smaller subsets cancel by the binomial theorem.
This is the Möbius inversion on the lattice of subsets.
\end{proof}

For the effects of joint
ablation of components the Möbius inversion is applied in~\cite[formula~(4)
and Proposition~2]{c5-gong}.
Detection of dependence still leaves open its sign and its correspondence to a
previously given linguistic distinction.

Thus, the error on continuations makes a common contribution to the training
of the lower unit. For an already obtained configuration, Theorem~\ref{c5:sk1}
tests whether the upper distinction follows its record. The conditions of
Theorem~\ref{c5:sk2} make it possible to indicate the act of reading itself.
Equality of natural predictions does not determine the sign of this reading.
Additional conditions can be checked by the distributions of the residuals,
by the actual operators or by the possibility of exact exchange.
The properties of tests by continuations and the rank estimates are analyzed
in Appendices~\ref{c5:context} and~\ref{c5:rank-app}. Two examples
in Appendix~\ref{c5:examples} show which stronger conclusions
are given by restrictions on the language and on the way of training.
The question of when the training itself ensures a small repeated
recognition remains open.

\paragraph{What is preserved along the actual training.}
An acquired reading may be destroyed by further training. For an affine reader its update at each step is known exactly, and this makes it possible to trace how its response to mixed inputs changes.

\begin{proposition}[Exact update of an affine reader]\label{c5:x3-update}
Consider an independent finite affine reader (Definition~\ref{p03a:d4}) not participating in the formation of its own inputs. We denote by $H_n$
all weighted natural inputs at step $n$, by $Z_n$
the weighted probabilistic residuals $q-p$, by $W_n$~--- the matrix of the reader, and by $\eta_n$~--- the step size. A trainable independent bias is included in the unit coordinate; for a fixed bias, $L^*$ below denotes the weighted target centered logits less this bias. Let $D_t=H_tC_t+U_t$ be a mixed contrast, where
$C_t=H_t^+D_t$, $H_t^*U_t=0$, and $T_t^*$ is the independent target; $l\le t$ are step numbers.
\begin{enumerate}
 \item Exactly
 $W_{n+1}=W_n-\eta_nZ_nH_n^*$ holds.
 \item The following decomposition holds:
 \begin{align}
  W_tD_t-T_t^*&=(W_tH_t-L^*)C_t+
  (L^*C_t+W_lU_t-T_t^*)\nonumber\\
  &\quad-\sum_{n=l}^{t-1}\eta_n Z_n(H_n-H_t)^*U_t .
  \label{c5:alg-H12}
 \end{align}
 \item The norm of the last part is at most
 $\|U_t\|_F\sum_{n=l}^{t-1}\eta_n\|Z_n\|_{\rm op}\|H_n-H_t\|_{\rm op}$.
 \item If the inputs are constant, the last term vanishes exactly;
 a direction never seen by the natural updates preserves
 the initial reading.
\end{enumerate}
\end{proposition}
\begin{proof}
\textit{Item~1.} This is a step of gradient descent: the gradient of the NLL with respect to the matrix of an affine reader is a weighted sum of products of probabilistic residuals and inputs (cf. Corollary~\ref{c5:t-softmax}).

\textit{Item~2.} This is a summation of the exact update of item~1, without freezing the inputs.

\textit{Item~3.} This is the triangle inequality and submultiplicativity of norms.

\textit{Item~4.} For constant inputs $H_n=H_t$.
\end{proof}

The first part of the decomposition~\eqref{c5:alg-H12} is bounded by $\sqrt{2L_{N,t}/\mu}\|C_t\|_{\rm op}$
under the corresponding positive curvature and the full natural
table; here $L_N$ is the natural excess of the risk (Definition~\ref{c4:r-natural-risk}). Thus the right-hand side of the norm estimate also contains $\|L^*C_t+W_lU_t-T_t^*\|_F$, which need not be small. The accumulated term on a late interval is estimated under the conditions of Theorem~\ref{ltint:p07:asym-60}.

\begin{proposition}[Accumulated term on a late interval]\label{c5:x3-tail}
Let the conditions of Theorem~\ref{ltint:p07:asym-60} hold (used here as a subsequent application), $\mathcal L_l=\Delta_l-d$, $\omega=1-\eta/(2K)\in[0,1)$, let the table $H$ be Lipschitz with constant $M_H$ along the trajectory and $\|Z_n\|_{\rm op}\leq Z_{\max}$. Here $\Delta_l$, $d$, $K$ and $\eta$ are the notation of that theorem. Then the accumulated term of the decomposition~\eqref{c5:alg-H12} is bounded by
\[
 \|U_t\|_F\frac{4\eta Z_{\max}M_H\sqrt{K\mathcal L_l}}{1-\sqrt\omega}.
\]
\end{proposition}
\begin{proof}
This follows from the tail bound $4\sqrt{K\mathcal L_n}$ and the geometric estimate $\mathcal L_n\leq\mathcal L_l\omega^{n-l}$.
\end{proof}

For bounded $U_t$ this term is small on a late interval; smallness of $W_lU_t$ does not follow from this. For a shared matrix its other gradient
contributions $-\sum_{n=l}^{t-1}\eta_nG_n^{\rm other}U_t$ are added; for a nonzero residual risk the full
error on the whole language cannot be replaced by the error on the sample without a proved factorization.

We now compare the aggregate operation at two steps of training. Let, under the conditions of finite tail length of ordinary GD,
\[
 B_t=\sum_{j\geq t}\|\theta_{j+1}-\theta_j\|,
\]
and let the aggregate difference of the mixed and natural responses
$V_\theta$ on fixed admissible histories be Lipschitz in
$L^2(\kappa)$ with constant $L$. Here
\begin{itemize}
 \item $B_t$~--- the length of the tail of the trajectory of parameters after step~$t$;
 \item $V_\theta$~--- the difference of the responses on mixed and natural histories at parameters~$\theta$;
 \item $\kappa$~--- the measure on the fixed admissible histories.
\end{itemize}
Then
\begin{equation}\label{c5:alg-C10}
 \|V_{\theta_T}\|_{L^2(\kappa)}
 \leq\|V_{\theta_t}\|_{L^2(\kappa)}+LB_t .
\end{equation}
The estimate follows from the Lipschitz condition at each step and the triangle inequality along the trajectory.
For summable jumps their tail is added.
Under coupling with the natural measure, dominated with constant $c$, and with coincidence of independently given targets, this gives
\[
 \sqrt{D_{M,T}}\leq\sqrt{cD_{N,T}}+\|V_{\theta_t}\|+LB_t ,
\]
where
\begin{itemize}
 \item $D_{N,T}$~--- the natural quadratic error $D_N$ (Definition~\ref{c4:r-natural-risk}) at step~$T$;
 \item $D_{M,T}$~--- the same quadratic error at step~$T$ in which the natural measure is replaced by the measure of mixed histories.
\end{itemize}
Indeed, the targets on a mixed history and on its natural pair coincide, hence the error on the mixed history equals the sum of the error on the natural pair and the difference of the responses $V_{\theta_T}$. The norm of the first term is at most $\sqrt{cD_{N,T}}$ by the domination condition, and the second is estimated by~\eqref{c5:alg-C10}.
What is preserved is the already acquired aggregate operation, not necessarily
every path. For a Lipschitz table $H$, similarly,
$\|H_T-H_t\|\leq L_HB_t$. By Weyl's inequality $\sigma_j(H_T)\geq\sigma_j(H_t)-L_HB_t$, hence a singular direction with scale
above $L_HB_t$ does not disappear. Here standard perturbation bounds for singular spaces are used (cf.~\cite{p03b-wedin1972}). For $\sigma_{\min}^+(H_t)=s_t>0$
the distance of the semantic space to the new rows is at most
the former distance plus $L_HB_t/s_t$. To check this, we take a unit vector $v$ of the semantic space and its projection $u=H_t^*w$ onto the row space of $H_t$, where $\|w\|\leq1/s_t$. The vector $H_T^*w$ lies in the row space of $H_T$, and $\|v-H_T^*w\|\leq\|v-u\|+L_HB_t/s_t$.
For an analytic risk function, an accumulation point inside the
analytic region and sufficient descent, finite length
follows from the convergence theorem for analytic GD; for
$\|g\|\geq c(R-R_*)^\beta$, $0\leq\beta<1$,
$B_t\leq2(R_t-R_*)^{1-\beta}/(c(1-\beta))$. Here $g$ is the gradient of the risk, and $R_*$ is the limit value of the risk. The last estimate is obtained by summing over the steps $j\geq t$ the inequality
\[
 (R_j-R_*)^{1-\beta}-(R_{j+1}-R_*)^{1-\beta}
 \geq(1-\beta)(R_j-R_*)^{-\beta}(R_j-R_{j+1})
 \geq\tfrac12c(1-\beta)\|\theta_{j+1}-\theta_j\| ,
\]
in which the first passage follows from the concavity of the function $x^{1-\beta}$, and the second from the condition of sufficient descent and the lower bound on the gradient.
A smooth bounded region and the descent conditions are checked separately.

\paragraph{Observability of all functions and the limit of the economic conclusion.}
A natural prediction may coincide for configurations that respond differently to tests with mixed inputs. We find out when the natural table observes all test errors. For a full natural table $Z$ and a fixed vector
of test errors $Y$ we put $A=DZ$, $U=DY$, $P_0=P_{\ker A}$. Here
\begin{itemize}
 \item $Z$ and $Y$~--- the full natural table and the vector of test errors as functions of the independent parameters;
 \item $D$~--- the derivative with respect to the independent parameters;
 \item $P_0$~--- the orthogonal projector onto the kernel of~$A$.
\end{itemize}
Then
\begin{equation}\label{c5:rr-Q}
 \operatorname{rank}\binom AU-\operatorname{rank}A
 =\operatorname{rank}(UP_0),\qquad U=(UA^+)A+UP_0 .
\end{equation}
The first equality holds because the kernel of the stacked matrix equals $\ker A\cap\ker U$ and has dimension $\dim\ker A-\operatorname{rank}(UP_0)$. The second is the decomposition $U=UA^+A+U(I-A^+A)$, in which $I-A^+A=P_0$.
On a regular neighborhood of constant rank of $A$ the inclusion
$\ker A\subseteq\ker U$ throughout the neighborhood is equivalent to
a local factorization $Y=h(Z)$. Indeed, by the constant rank theorem the sets of equal values of $Z$, that is, the fibers of $Z$, are there manifolds with tangent space $\ker A$, and the inclusion means that the derivative of $Y$ along the fibers is zero. Conversely, differentiation of the equality $Y=h(Z)$ gives $U=Dh\,A$. Under this inclusion, on a connected regular fiber
$Y$ is constant; the values on different components of the fiber may differ.
If at a point $\theta_0$ with a regular neighborhood of constant rank $Y(\theta_0)=0$ and $UP_0\ne0$, then there are arbitrarily close to it
points with the same full natural prediction and a nonzero
test defect: along a curve that leaves $\theta_0$ in the fiber of $Z$ with velocity $v\in\ker A$, $Uv\ne0$, the derivative of $Y$ at the initial point equals $Uv$. If the original point is a minimum of the full
risk, sufficiently close such points are also minima, since the full risk depends on the parameters only through $Z$.
This result is conditional and concerns the given language and catalog,
and not a specially constructed artificial example.
For analytic tables the maximal ranks are attained
on open dense sets, but trained minima may
belong to a singular set.
For a minimum inside a smooth analytic region, a nonzero
continuous defect in its neighborhood and, when required,
a persisting positive saving, the conditions of strong descent
and of stopping at zero gradient give local stability
by~\cite[Proposition~3.3, Theorem~3.2]{c4-absil}: an open set
of starts remains in the chosen neighborhood and converges to critical
points with a nonzero defect under the conditions of the indicated theorem.
This is not a proof that such an outcome is typical for modern models.

Let $K$ be the map of all direct local changes of the actual
operators with respect to the independent parameters on the full catalog,
including natural and mixed histories. By the chain rule
$A=A_0K$, $U=U_0K$, hence the additional rank does not exceed
$\operatorname{rank}K-\operatorname{rank}A$.
Under saturation $\operatorname{rank}A=\operatorname{rank}K$
the natural differential sees all these directions.
If in a regular chart a gauge
$h(z_*)=0$ is additionally proved independently and $h$ is Lipschitz with constant $M_h$,
then $\|Y\|^2\leq M_h^2\|Z-z_*\|^2$, and for positive
curvature of the expected risk $\|Y\|^2\leq2M_h^2L_N/\mu$.
Identifiability alone does not give a gauge. Directions unused
by the expected risk cannot be removed from $K$ by definition.
For physical transfer, actual compatible
substitutions and separating uses, that is, uses (Definition~\ref{ltint:p06:use}) on which the responses to different classes differ, are further necessary, and for directed
training on mixed trials, additional conditions of Chapter~\ref{sec:ltint-homomorphism}.

\section{The Invariant Nature of Semantic Units}
\label{sec:ltint-semantic-invariants}

In the third chapter we studied which properties of the internal representations
of a transformer are preserved under consistent transformations of the
components of its computation. In the fourth chapter we established which
of these properties are accessible to the computational operators.

We now fix a trained transformer and change the text itself.
We reformulate one of the premises of an argument in different words, preserving its meaning.
In doing so, even those properties of the internal representations may change
that are invariant under all the symmetries of the transformer
under consideration. What, then, must remain unchanged in passing
from one formulation to another?

We turn to the definition of a semantic unit given in the second chapter.
If one of the arguments of a semantic operation is replaced by an equivalent one,
the operation remains admissible in exactly the same cases and in every
case yields an equivalent result. Starting from this property, we formulate
requirements on the internal representations of the transformer and determine
which of the accessible invariants, individually or jointly,
satisfy these requirements. In this way we arrive at a third classification~---
the \emph{classification of semantic invariants}. It covers all
twelve families of invariant structures singled out in the third chapter.

We distinguish \emph{invariance} and \emph{sufficiency}. A semantic invariant is preserved under any equivalent replacement of an expression. At the same
time, it may take the same value on different semantic
units. A collection of accessible features is sufficient if from it
one can recover all the semantic distinctions essential for the given type.
At the same time, it may also preserve information about the form of the expression.

The ensemble character of the representations is especially essential here.
When the formulation changes, each of the features may change
separately, while some relation between them remains
unchanged and uniquely determines the meaning.

Does the transformer itself make use of the value that we have managed to
recover? Let us return to our argument. This time we change
the meaning of the premise itself so that, with the same rule of inference and the same
remaining premises, a different conclusion is obtained. We use
the substitution method of the preceding chapter. If in both cases
we have managed to trace how the internal record of the premise is formed,
we replace the first record by the second, keeping the remaining independent data.
Shall we obtain precisely the conclusion prescribed by the rule of inference?

Thus arises the problem of localizing the carrier of a semantic unit.
We establish when only some of the ports
at a chosen boundary of the computation suffice to transmit a value. We find the minimal number of such
ports, taking into account that some messages can be replaced only
jointly. We show that the lower and upper bounds obtained for this
minimum are attained already in a causal transformer with a single block.

Finally, we determine how many distinct semantic units can be
identified at a given boundary of the computation and under what conditions their
list is complete. If one and the same value of a given type is transmitted by
several groups of ports, the corresponding semantic unit
is counted only once.

The chapter is organized as follows. In Subsection~\ref{p06:content} the semantic content is fixed independently of the model by an external signature, the complete live interface is introduced on the side of the transformer, and an information criterion is proved: which distinctions the actual reading must preserve so that the signature can be recovered from it. In Subsection~\ref{p06:carrier} we verify that the transformer not only stores a value but also uses it. There we introduce the projection of a record and measurable participation, consider the substitution of a previously formed record, classify the invariant carriers, and specify the trial of the output record and of its transport. In Subsection~\ref{p06:trials} we specify the profile of the trial and the finite criterion by which the proper groups of ports that transmit the value are selected. Subsection~\ref{p06:minimal} decomposes the problem into atoms of joint replaceability, gives a criterion for the existence of a proper group, and gives an exact formula for its least size. Subsection~\ref{p06:sharpness} shows that the lower and upper bounds on this size are attained on a causal transformer with one block. Subsection~\ref{p06:count} counts the distinct semantic units confirmed at the complete live boundary and describes the transition to Chapter~\ref{sec:ltint-homomorphism}.

\subsection{Content, attainable interface and the action of the reader}
\label{p06:content}

In this subsection the semantic content and the observations are fixed independently of the parameters of the transformer, and are then compared with what the transformer actually reads. Definition~\ref{ltint:p06:g6-01} introduces the external signature, Definition~\ref{ltint:p06:interface} the complete live interface, and Definition~\ref{ltint:p06:use} the use and the row of a constructor; the remark that follows recalls the equality relation of values and the algebra of functions (Definition~\ref{p03b:d-observation}), in the language of which the criteria of the chapter are written, and introduces their notation. Proposition~\ref{ltint:p06:g6-02} gives the information criterion on the complete boundary, and Proposition~\ref{ltint:p06:g6-03} gives its refinement by the continuation law. Corollary~\ref{ltint:p06:g6-04}, Lemma~\ref{ltint:p06:g6-05} and Corollary~\ref{ltint:p06:reconstruction} transfer these conclusions to joint masses, contrasts and joint probability measures.

The physical data are taken at the complete live boundary of Definition~\ref{ltint:p00:boundary}, and for probabilistic continuations the joint measure of Theorem~\ref{ltint:p00:f14} is used. The independent semantic signature is specified by the language, and not by the computational profile.

A semantic unit is formed and reused inside the transformer (Chapter~\ref{c5:chapter}). To verify which unit an internal value carries, we need a label that is specified without reference to the model. Such a label is the external signature: it assigns to each manifestation a column of linguistic observations from which the class of its content is recovered.

\begin{definition}[External signature]
\label{ltint:p06:g6-01}
In accordance with Definition~\ref{p01:d16}, a semantic unit is a pair $(q,[s])$. Let $D$ be a finite domain of attained manifestations (Definition~\ref{p01:d02}) of a single type $q$ with labeling, let $x\in D$, and let $\mathcal K_q$ be a sufficient system of contexts (Definition~\ref{p01:d15}) fixed before the choice of the parameters $\theta$. The \emph{external signature} of the manifestation $x$ is
\[
 P(x)=P_q(s(x)).
\]
Here
\begin{itemize}
\item $s(x)$ is the content of the manifestation $x$;
\item $P_q$ is the column of linguistic observations over the contexts from $\mathcal K_q$ (the signature of Definition~\ref{p01:d16}) with labels of type and of definedness; equality of columns is equivalent to equality of classes.
\end{itemize}
In the case of ambiguity, the declared joint object is taken, including the links between alternatives and their relative masses. For each context observed through the continuation law (Definition~\ref{p01:d18}), one and the same readout of this law is fixed for the language and for the model (Definition~\ref{c5:target}). When the complete law is required, the readout is the identity.
\end{definition}

\begin{example}
In the world of Subsubsection~\ref{p01:example}, the expressions ``A immediately precedes B'' and ``B immediately follows A'', when parsed as propositions, have one content $(A,E,B)$ and therefore one external signature. The propositions $(A,E,B)$ and $(B,E,C)$ are both true and coincide under the observation of truth. However, the context $\operatorname{Path}(\square,(B,E,C))$ separates them: in the first case a path from $A$ to $C$ is obtained, and in the second the operation is undefined. Therefore, if this context belongs to $\mathcal K_q$, their external signatures are different.
\end{example}

On the side of the transformer we must indicate which internal data are considered and through what the value can influence the answer. The complete live interface collects all such data at a single boundary. If some path to the observation bypassed the interface, a conclusion about the carrier of the value would be wrong.

\begin{definition}[Complete live interface]
\label{ltint:p06:interface}
We fix a single causal model, a complete live boundary $\zeta$ (Definition~\ref{ltint:p00:boundary}), a marking of readers and a class of interventions (Definition~\ref{ltint:p00:f11}). The \emph{marking of readers} indicates, for each value at the boundary~$\zeta$, the subsequent operators that read it; that is, it specifies the reading marking (Definition~\ref{p03a:d4}) of each of these operators, and a reader is understood in the sense of the same definition. A port is understood in the sense of Definition~\ref{p03b:d-probes}; at the boundary, a port is a separately addressable part of the complete state, for example the output of one attention head. A \emph{site} is a declared group of ports at the boundary together with the type of the values considered in it. A \emph{trace} is a run of the computation on one input together with all the values at the boundary. A trace is \emph{natural} if the computation proceeds without an intervention, and \emph{modified} if an intervention has been performed.

We denote:
\begin{itemize}
\item $Z(x)$ is the complete state at the boundary;
\item $R(x)$ is the joint actual reading, that is, the collection of values that the marked readers receive from the boundary;
\item $Y(x)$ is the column of responses to the declared probes, that is, to the labeled admissible inputs, as in Chapter~\ref{p03b:chapter};
\item $b$ denotes the identical remaining arguments of the continuation, including the labels of the context.
\end{itemize}
For several experiments, a tuple over $b$ with explicit domains of definedness is taken. The interface is called \emph{complete} if the variable paths to the observation under consideration pass through the data included in the interface. Bypass paths, masks, memory, routing and the current prediction either belong to the interface or are fixed.
\end{definition}

\begin{example}
Suppose the boundary passes after the attention layer of some block, before the addition in the residual connection. Then the complete live interface contains the outputs of the heads of this layer and the input of the block that is still needed by the residual connection. When text is generated with a cache of keys and values, the cache also belongs to the interface. An interface composed only of the outputs of the heads is incomplete: the path through the residual connection bypasses it.
\end{example}

The value $S(x)$ of Definition~\ref{c5:target} may fail to distinguish all classes of $P$. The passage from it to the complete signature requires a separate check. The system of observations is preserved even when a single trace is selected. The layer, the address and the number of physical copies do not change the type. For a random continuation, the laws are compared, or a common fixed source of randomness if it is part of the contract. The horizon and the depth are determined by linguistic continuations (Proposition~\ref{p01:t22}).

The trials of this chapter and of the next compare the response of the model with the law of the language on individual presentations of expressions. These presentations and the tuples of classes of arguments of constructors receive names.

\begin{definition}[Use and row of a constructor]\label{ltint:p06:use}
A \emph{use} is a presentation of an expression of some semantic class in a declared text context, on which the response of the model is compared with the law of the language (cf.\ Definition~\ref{c5:target}). A use is called \emph{separating} for two classes if their responses on it differ. A \emph{row} of a constructor is the tuple of classes of its operands. A row is called \emph{defined} if the constructor is defined on it, and \emph{undefined} if its strict totalization (Definition~\ref{p01:d08}) gives~$\bot$ on it.
\end{definition}

The criteria of the chapter compare which manifestations are indistinguishable for different maps. For this purpose, each map is assigned the equality relation of its values and the algebra of functions constant on the classes of this relation.

\begin{remark}[Notation for the equality relation of values and the algebra of a map]
The equality relation of values and the algebra of functions constant on its classes are defined in Definition~\ref{p03b:d-observation}. In this chapter, for a map $V$ defined on a domain $D$, the following notation is used:
\begin{itemize}
\item $K_V$ is the equality relation of values of the map $V$: manifestations $x$ and $y$ are in this relation if $V(x)=V(y)$; in the notation of Definition~\ref{p03b:d-observation} this relation is $E_V$;
\item $\mathcal A(V)$ is the algebra of real functions constant on the classes of the relation $K_V$.
\end{itemize}
\end{remark}

The inclusion $K_V\subseteq K_W$ means that equality of values of the map $V$ implies equality of values of the map $W$.

If the transformer reproduces the signature exactly, then everything that the signature distinguishes must be distinguished both by the actual reading and by the complete state. The following proposition writes this requirement as inclusions of relations and indicates when the signature can be recovered from the reading.

\begin{proposition}[Information criterion on the complete boundary]
\label{ltint:p06:g6-02}
Let $R$ be computed from $Z$, and let $Y=G(R)$ with the remaining arguments fixed.
\begin{enumerate}
\item For exact learning $Y=P$ on $D$, the inclusions
\[
 K_Z\subseteq K_R\subseteq K_P.
\]
are necessary.
\item The condition $K_R\subseteq K_P$ is necessary and sufficient for the existence of a unique consistent map from the image of $R$ onto the attained image of $P$.
\item For an accessible sufficient intermediate carrier $I$ (Definition~\ref{p03b:d-carrier}), the inclusions
\[
 K_R\subseteq K_I\subseteq K_P.
\]
are necessary and sufficient.
\end{enumerate}
\end{proposition}
\begin{proof}
\textit{Item~1.} Deterministic operators give equal values on equal inputs. Induction along the topological order of the complete graph gives the factorizations, from which the inclusions follow.

\textit{Item~2.} The map $R(x)\mapsto P(x)$ is well defined exactly under the inclusion $K_R\subseteq K_P$ and is unique on the image.

\textit{Item~3.} We apply Theorems~\ref{p01:t19} and~\ref{p03b:b2-2}.

The existence of these mathematical maps does not imply that they are computed in separate physical nodes.
\end{proof}

If the signature contains continuation laws, then after each next symbol of the text it must be updated in the same way as the law itself, that is, by the conditional probability. The following proposition shows that the standard computation step, performed without an intervention, gives exactly this update on an attained live state.

\begin{proposition}[Refinement by the continuation law]
\label{ltint:p06:g6-03}
Let $z$ be an attained live state with residual horizon $h$, let the probability of the first symbol $a$ be positive, and let the step be admissible.
\begin{enumerate}
\item The equality
\begin{equation}\label{p06:conditional}
 Q_{U_a(z)}(w)=\frac{Q_z(aw)}{Q_z(a)}.
\end{equation}
holds.
\item If the signature contains the required prefix events, the update is correct on the classes from horizon $h$ to $h-1$.
\end{enumerate}
Here
\begin{itemize}
\item $Q_z$ denotes the probabilities of admissible events of continuation from the state $z$ together with their types;
\item $U_a(z)$ is the standard state after the symbol $a$;
\item $w$ is a consistent event of the residual continuation;
\item $Q_z(a)$ is the sum of the probabilities of all admissible completions after $a$.
\end{itemize}
\end{proposition}
\begin{proof}
\textit{Item~1.} Causality ensures that the subsequent distributions coincide in the branch of the original law and after the standard step. Therefore $Q_z(aw)=Q_z(a)Q_{U_a(z)}(w)$. For a positive denominator we divide.

\textit{Item~2.} Equal complete signatures give equal numerators and denominators. Induction on the length gives the refinement by a fragment.

Similar updates are used in the theory of residual stochastic languages and of predictive state representations~\cite{p06-denis2006,p06-littman2001}.
\end{proof}

For zero mass the division is undefined. EOS terminates the branch, and a forced token has its own contract. The branches cannot be renormalized independently after the events are restricted. Equality of the first prediction alone does not ensure equality of the second. The residual horizon is also essential: when it decreases, the required event is contained in the original signature. For a sliding window of constant length, the new edge of the window may contain a previously unobserved symbol; a corresponding counterexample is given by Wang and Dai~\cite[Proposition~2]{g10-wang-dai2026}.

For exact learning, the update factor is isomorphic to the attained external factor. If the signature is a joint law, its update after several observations can be performed sequentially or all at once: the intermediate normalization cancels. For this we introduce the normalization of a mass by a kernel.

\begin{corollary}[Joint masses and contrasts]
\label{ltint:p06:g6-04}
Let $K,L$ be nonnegative compatible kernels, let $\pi$ be a mass, and let $\Phi_K(\pi)$ be the normalization of $\pi K$ by its sum. Then, for positive denominators,
\[
 \Phi_L(\Phi_K(\pi))=\Phi_{KL}(\pi).
\]
\end{corollary}
\begin{proof}
The equality follows from the laws of composition of masses of Chapter~\ref{sec:p01}: the first normalization constant cancels.
\end{proof}

When alternatives are added, their relative masses before normalization are preserved. For example, uniform binary roles with equality and with opposition have identical marginals but different joint observations. The relation to an actual multiplace act of reading (Definition~\ref{c5:x2-act}) requires Proposition~\ref{c4:t104} and Subsection~\ref{p06:carrier}.

The \emph{upper observation} is the observation by which the use of the lower unit in an upper pattern is judged (the observation $F_{*,i}$ of Definition~\ref{c5:target}). If it depends on the model only through the laws that the model produces, then it cannot be changed without changing at least one law. The following lemma records this observation.

\begin{lemma}[Change of the upper observation]
\label{ltint:p06:g6-05}
If the upper observation is a function of the same laws on natural and modified traces, its change requires a change of at least one law.
\end{lemma}
\begin{proof}
A function takes equal values on equal arguments.
\end{proof}

\begin{example}
The difference of two logits equals the logarithm of the ratio of positive probabilities and is therefore a function of the law. A common shift of the logits is not determined by this ratio.
\end{example}

An additional observable coordinate is checked separately by Proposition~\ref{ltint:p06:g6-02}.

If the semantic object is a joint probability measure and the signature is obtained from it by linear observations, then the measure can be recovered from the signature in a stable way. For this it suffices that the observations do not compress the attained differences by more than a given positive number.

\begin{corollary}[Stable reconstruction of a joint measure]
\label{ltint:p06:reconstruction}
Let the semantic object be a joint probability measure $R_s$, and let a sufficient external signature have the form $P_s=(K_cR_s)_c$. Let $\mathsf K$ be the composite observation operator having a lower singular bound $\sigma>0$ on the linear span of the attained differences $V$. We fix a single reference measure $R_0$ from this family, so that $R_s-R_0\in V$ for each meaning being compared. Then the mathematical reconstruction
\[
 \widehat R(Q)=R_0+(\mathsf K|_V)^+(Q-\mathsf KR_0)
\]
satisfies the inequalities
\begin{equation}\label{p06:alg-F6}
 \|\widehat R(Q)-R_s\|\leq\sigma^{-1}\|Q-P_s\|,\qquad
 \|\widehat R(Q)-\widehat R(Q')\|\leq\sigma^{-1}\|Q-Q'\|.
\end{equation}
Here
\begin{itemize}
\item $K_c$ is the column-stochastic observation matrix in the context $c$, as in Proposition~\ref{p01:t38};
\item $(\mathsf K|_V)^+$ is the pseudoinverse operator of the restriction of $\mathsf K$ to $V$;
\item $Q,Q'$ are the observed signatures.
\end{itemize}
\end{corollary}
\begin{proof}
This is Proposition~\ref{p01:t38} applied to the measure $R_s$ and the signature $P_s$.
\end{proof}

If necessary, orthogonal projection onto the simplex preserves both bounds. This is a mathematical interpretation of the observations, and not an additional physical decoder. If the observations do not separate the hidden distinctions, only the observable factor remains. We do not replace the joint measure by the product of the marginals and do not require the model to choose a unique hidden interpretation.

\subsection{Actual reading and the invariant carrier}
\label{p06:carrier}

Informational sufficiency does not certify use of the value. Therefore in this subsection we consider separately the replay of the computation, the substitution of a previously formed record (Definition~\ref{c5:s6-1}) and the coincidence of actual operations with external operations. Lemma~\ref{ltint:p06:g6-06} justifies the replay on the complete marked boundary. Definitions~\ref{ltint:p06:g6-07} and~\ref{ltint:p06:g6-08} introduce the projection of a record and measurable participation. Subsubsection~\ref{p06:formed-record} considers the substitution of a previously formed record, Subsubsection~\ref{ltint:p06:behavioral} the behavioral carrier, Subsubsection~\ref{p06:classification} the selection of invariants relative to the content, and Subsubsection~\ref{ltint:p06:output-test} the trial of the output record and of its transport.

The substitution experiments rest on a simple property of the complete boundary. If values taken from some trace are written onto it, then the remaining part of the computation gives the same answer as in that trace.

\begin{lemma}[Replay on the complete marked boundary]
\label{ltint:p06:g6-06}
Replay of the entire natural or the entire modified sequence of values on the complete live boundary, with the same remaining arguments, gives the corresponding original answer, including for dependent queries.
\end{lemma}
\begin{proof}
In the topological order, the marked node receives the recorded value, and every other node receives the former set of values of its parents. For a mixed choice some of the parents may change; the lemma does not assert that a mixed trace coincides with the original one.
\end{proof}

If all the varied prefix--suffix paths pass through the outputs of attention, it suffices to mark them. In the general profile, the domain of consistent interventions of Subsection~\ref{p03b:b6} also includes memory, routing and bypass paths. Causal alignment and the replacement of internal variables are considered in~\cite{p03b-geiger2025,c5-makelov}; here a complete actual interface is required, and not merely external decodability.

The record of a value at the boundary may contain, besides the value itself, an admixture of the form of the expression. The projection of a record singles out the part of it that is a function of the value: the record is projected onto a given space of functions of the value.

\begin{definition}[Projection of a record]
\label{ltint:p06:g6-07}
Let $S$ be a declared value of Chapter~\ref{c5:chapter}, and let $H\subseteq L^2_0(S)$ be a subspace specified independently of the choice of the carrier, with an orthonormal basis $h$ and positive masses of the classes. The \emph{projection} of the marked record $Z$ is
\[
 J=P_H Z=D_Hh .
\]
Here
\begin{itemize}
\item $L^2_0(S)$ is the space of centered functions of the value $S$ with finite second moment;
\item $P_H$ is the orthogonal projector onto $H$;
\item $D_H$ is the matrix of coefficients of the projection, computed coordinatewise.
\end{itemize}
\end{definition}

For full column rank of $D_H$, equality of $J$ is equivalent to equality of $h$. For $H=L^2_0(S)$ the projection is the centered conditional mean:
\[
 J=\mathbb E[Z\mid S]-\mathbb EZ.
\]
This follows from the orthogonality of the residual to functions of $S$. A proper $H$ may fail to preserve all distinctions. For a fixed linear change of coordinates the projection commutes with it, while for a nonlinear one the intervention itself must be transferred.

\begin{example}
Let $S$ take the values $\pm1$ with equal masses, $H=L^2_0(S)$ and $h=S$. Let the record be $Z=S+\xi$, where $\xi$ is independent of $S$ and $\mathbb E\xi=0$. Then $J=\mathbb E[Z\mid S]-\mathbb EZ=S$: the projection removes the admixture $\xi$, which is unrelated to the value.
\end{example}

The projection shows that the value is recorded, but not that the answer depends on it. The participation of the record is measured by how much the removal of the record changes the answer along the natural contrast.

\begin{definition}[Measurable participation]
\label{ltint:p06:g6-08}
The participation of the record is measured by the directed effect of Chapter~\ref{c4:chapter} (Definition~\ref{c4:e115-e228-e236-45-1-}, formula~\eqref{c4:effect}). We define
\[
 u=QY/a,\qquad j_H=\langle u,Q(Y-Y^-)\rangle,
\]
where
\begin{itemize}
\item $Q$ is the upper contrast projection;
\item $a=\|QY\|>0$ is the norm of the natural contrast;
\item $Y^-$ is the answer under removal at the original boundary;
\item $\varepsilon_{\rm tr}\ge0$ is the proved defect of the projection under transport of the intervention to an earlier boundary (Proposition~\ref{c5:t134}).
\end{itemize}
\end{definition}

If $j_H>\varepsilon_{\rm tr}$, the removal has changed the value of at least one port of the complete live boundary: with unchanged ports the answer would not change (Lemma~\ref{ltint:p06:g6-06}), and the participation would not exceed the defect of the transport. For admissible subsets of events, we mix the removed and the natural outputs. The empty group gives zero contrast, and the full group gives $j_H$. If the full set also covers the necessary informational distinctions, finiteness gives an inclusion-minimal group with both properties. It may be the full one; monotonicity is not required. This is a group-level sufficient conclusion about the use of a distinction (the condition $j_U>0$ of Definition~\ref{c4:e115-e228-e236-45-1-}), and not the strengthened condition $j_U>a_U/2$ of the same definition.

\begin{remark}[Domain of witnesses of learning]
\label{ltint:p06:g6-09}
In the smooth learnable profile of Theorem~\ref{c4:t170}, for $\Delta_1,\Delta_2<0.0010$ and $C_{\rm cut}<1.20$, the threshold
\[
 j>0.9-\sqrt{1.20^2-0.9^2}>0.106.
\]
is attained. This is an attainment in finite time, and not a conclusion about a local minimum or exact exchange.

Consider a separate sign experiment from the proof of finite attainability (Subsubsection~\ref{c4:finite}). From $|a_0b+\kappa c_0-1|<0.02$ and $|\kappa c_0|<0.04$ it follows that $a_0b>0.94$. For $h'=a_0\chi'$ we have
\[
 Y'_2=w(a_0b\chi'+\kappa c_0uv),\qquad
 w\chi'Y'_2\ge a_0b-|\kappa c_0|>0.90.
\]
Here $u,v,w,\chi'$ are signs. For a separately verified uniform error smaller than $0.90$ on the mixed rows, the sign is transmitted exactly. This is not the accuracy of the complete real-valued answer or of the law.
\end{remark}

\subsubsection{Substitution of a previously formed record}
\label{p06:formed-record}
In a substitution experiment, the record of a value is taken from a run on one input and inserted into a run on another input. The donor and the recipient are defined in Definition~\ref{c5:x2-subst}: the input from which the record is taken is the donor, and the input into whose run it is inserted is the recipient. Substitution is understood in the sense of the same definition.

\begin{figure}[tbp]
\centering
\includegraphics[width=\textwidth]{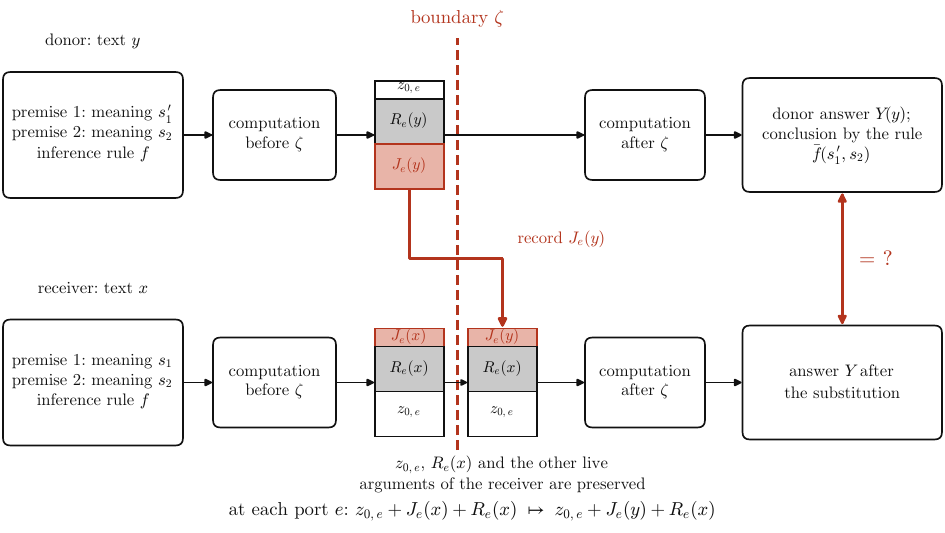}
\caption{The substitution method. At the chosen boundary $\zeta$ the record $J_e(y)$ of the value taken from the donor run is written into the ports $e$ of the recipient run; the residual $R_e(x)$ and the other independent data are preserved. The answer is compared with the conclusion prescribed by the rule of inference.}
\label{fig:substitution}
\end{figure}

At an early boundary (Definition~\ref{c5:s6-1}) the record changes before copying and affects both branches. At a late marked boundary, the substitution at each required port $e$ has the form
\[
 z_{0,e}+J_e(x)+R_e(x)\longmapsto z_{0,e}+J_e(y)+R_e(x).
\]
Here
\begin{itemize}
\item $x$ is the recipient and $y$ is the donor;
\item $z_{0,e}$ is the mean value of the record at the port $e$;
\item $J_e$ is the projection of the record at the port $e$ (Definition~\ref{ltint:p06:g6-07});
\item $R_e(x)$ is the residual of the recipient at the port $e$.
\end{itemize}
What is needed are the formation (Definition~\ref{c5:reader}), the traceability of the record and the same actual reader on admissible arguments. Replacement of entire ports below does not replace this experiment (Fig.~\ref{fig:substitution}).

The following proposition estimates how far the answer of the recipient after the substitution deviates from the natural answer of the donor, and indicates the conditions under which the substitution is exact.

\begin{proposition}[Transfer of a donor record]
\label{ltint:p06:g6-10}
\begin{enumerate}
\item Under the conditions of Corollary~\ref{c5:sk6}, for $\rho_{\max}\le\kappa$ the deviation of the centered class means is bounded by
\[
 \sqrt{\kappa^2+(\sqrt{n-1}\,\kappa+\varepsilon)^2}.
\]
\item For a fixed compatible pair, by Lemma~\ref{p07:t06a}, the deviation from the natural answer of the donor in the norm over contexts is bounded by
\[
 \sum_e L_e^R\|R_e(x)-R_e(y)\|.
\]
\item In the notation of this lemma, the pairwise estimate through the residual budget equals
\[
 \sqrt{\frac1{\mu(x)}+\frac1{\mu(y)}}\,B.
\]
\item For independent rows of the full admissible product, the root-mean-square estimate does not exceed $\sqrt2 B$. To recover the external class, the error of the natural donor in the same norm is added.
\item At minimum cost and for $\alpha>0$, a sufficient reserve of positive participation is given by Theorem~\ref{c5:t167}; for $\alpha=0$ we obtain $j_Y=a$.
\item For exactness in Corollary~\ref{p07:t06b}, we require that for each $\eta>0$ there exist an admissible exact competitor of the same form of cost not exceeding $a+\eta$, preserving the required functions and the other resources. Then $C\le a$, and from
\[
 a\le b+\alpha B,\qquad C=b+B,\qquad \alpha<1
\]
it follows that $B=0$, $C=a$, and the substitution is exact relative to the natural answer of the donor.
\end{enumerate}
\end{proposition}
\begin{proof}
\textit{Item~1} concerns the class means. An estimate of the mean is not an estimate of each row: opposite errors may compensate.

\textit{Item~2.} Lemma~\ref{p07:t06a} is applied.

\textit{Item~3.} The pairwise estimate follows from the weighted Cauchy--Schwarz inequality for two distinct rows, as in Lemma~\ref{p07:t06a}; if the rows coincide, the deviation is zero.

\textit{Item~4.} Independent centered copies give twice the variance of the difference.

\textit{Item~5} is the statement of Theorem~\ref{c5:t167}.

\textit{Item~6.} If $C>a$, the choice $\eta<C-a$ contradicts the cost minimum. The inequalities give $(1-\alpha)B\le C-a\le0$, whence $B=0$.
\end{proof}

\begin{example}
The counterexample of Remark~\ref{c5:square} shows that the three checks are independent. Let $u,v,w$ be independent signs and $h=uv$. Removal of $h$ annihilates $h^2uvw$, yet replacement by another sign does not change the answer. For $Z=(u,v)$ and $H=\operatorname{span}(uv)$ the projection of the record is zero, although for $Y=uvw$ we have $QY=Y$, $a=1$.
\end{example}

Therefore the presence of a contrast, participation under removal, and following the value are checked separately.

\subsubsection{Behavioral carrier}
\label{ltint:p06:behavioral}
We now relate the external semantic units to the classes of actual responses, to the behavioral realization of the constructor and to the projections of the record. A constructor is understood in the sense of Chapter~\ref{sec:p01}. Its \emph{behavioral realization} by an actual segment $F$ is the equality~\eqref{ltint:p06:eq:behavioral} from the proof of Proposition~\ref{ltint:p06:g6-11}: the class of the result of $F$, recovered from the responses, equals the value of the induced operation on the classes of the arguments, and the domains of definition coincide.

\begin{proposition}[Correspondence of classes and actual responses]
\label{ltint:p06:g6-11}
We fix the complete interface and all the separating continuations of one use. For a partial constructor $f$ we specify an actual segment $F$, the input and output boundaries, the domain of admissible tuples with all representatives, and the undefinedness label $\bot$. Linked arguments are taken jointly.
\begin{enumerate}
\item Exactness requires that the distinctions of $P$ be preserved in $R$.
\item The classes of natural responses are in a one-to-one correspondence with the covered external semantic units.
\item A consistent change of coordinates preserves this correspondence.
\item Under informational sufficiency of the input, the behavioral realization of $f$ is equivalent to coincidence of definedness in both directions and of all observations of the result on every declared compatible tuple.
\item Under the conditions of the projection of a record (Definition~\ref{ltint:p06:g6-07}), the distinctions $h$ are preserved if and only if $D_H$ annihilates no nonzero attained difference $h(x)-h(y)$.
\item A positive removal contrast establishes the change of at least one reading at the complete boundary, but not the transmission of a specific value.
\end{enumerate}
\end{proposition}
\begin{proof}
\textit{Items~1 and~2.} By completeness of the boundary and exactness, $K_R\subseteq K_Y=K_P$ on $D$. Therefore $[x]_{K_Y}\mapsto(q,[s(x)])$ is well defined and bijective on the covered classes. Equality of kernels without coincidence of the given values admits a permutation of answers, for example $Y=-P$ on signs.

\label{ltint:p06:g6-12}
The algebraic form of this correspondence is as follows. On the finite domain $D^*$ of natural and admissible modified traces, $\mathcal A(Y)\subseteq\mathcal A(R)$ with the same remaining arguments. The algebra of responses is generated by the coordinates and the indicators of discrete observations: for a chosen column and each other column we choose a distinguishing coordinate, subtract its value on the other column and divide by the nonzero difference. The product gives the indicator of the chosen column (for the only column, the constant 1). The restriction to $D$ satisfies
\[
 \operatorname{res}\mathcal A(Y)=\mathcal A(P),\qquad
 \mathcal A(Y)/\ker(\operatorname{res})\simeq\mathcal A(P).
\]
Any function of natural responses extends to the remaining values; two functions have the same restriction exactly when their difference lies in the kernel. An additional coordinate preserves the correspondence if and only if it is constant on the $P$-classes in $D$. Computation of the indicators by a separate neuron is not asserted.

\textit{Item~3.}\label{ltint:p06:g6-13}
Under a bijective change of coordinates $T_e$ of each marked edge, we transport the operator of the node, the shared parameters, the domains of admissibility, the observations and the interventions themselves. Induction on the graph gives the transformed values of the original nodes; equality of readings is preserved in both directions (Proposition~\ref{p03b:b1-3}).

\textit{Item~4.}\label{ltint:p06:g6-14}
On the presented inputs we define $\pi_i(z_i)$ as the class recovered from $R_i$. By Theorems~\ref{p01:t24},~\ref{p01:t06} the contexts give a congruence of partial operations taking the depth into account. We check the coincidence of definedness and, when defined, for each separating context $d$
\[
 O_\theta^d(F(z))=O^d(f(s_1,\ldots,s_r)).
\]
Here $O_\theta^d$ is the standard response and $O^d$ is the linguistic observation with the same readout of the law. If two input tuples give one output state, all responses are equal, and by sufficiency of the observations the classes of the results are equal. Therefore $\pi_{\rm out}$ is well defined on the attained output, and
\begin{equation}\label{ltint:p06:eq:behavioral}
 \pi_{\rm out}(F(z_1,\ldots,z_r))=
 \bar f(\pi_1(z_1),\ldots,\pi_r(z_r))
\end{equation}
with coincidence of the domains. Conversely, under such an equality and an identification of actual and linguistic columns by the given values, applying any coordinate gives the required trial. An arbitrary numbering of classes is insufficient.

\textit{Items~5 and~6.}\label{ltint:p06:g6-15}
We have $J(x)-J(y)=D_H(h(x)-h(y))$. Full column rank is sufficient; for the attained differences only the stated kernel criterion is necessary. A change of the orthonormal basis $h\mapsto Oh$ replaces $D_H$ by $D_HO^{\mathsf T}$. Under an invertible affine change $Z\mapsto AZ+b$, centering gives $J'=AJ$. If the readings at the complete boundary were unchanged, the answer would not change by Lemma~\ref{ltint:p06:g6-06}, and the removal contrast would be zero. Informational sufficiency and positive participation may be provided by different ports; the minimal group may be the full one.
\end{proof}

This is an application of earlier results, and not a universal statement about a local carrier. The witnesses of Remark~\ref{ltint:p06:g6-09} establish their own thresholds, and not the learning of the whole law. Physical extractability of the projection from a state with a residual does not follow from its full rank.

\subsubsection{Selection of invariants relative to the content}
\label{p06:classification}
The carrier of a semantic unit must not depend on the form of the expression and at the same time must distinguish all essential semantic distinctions. The first property is called invariance, the second sufficiency. Here both properties are written in the language of the algebras of Definition~\ref{p03b:d-observation}.

\begin{definition}[Invariance and sufficiency]
\label{ltint:p06:g6-16}
A \emph{semantic invariant} is a feature $u$ that is accessible through $R$ (Definition~\ref{p03b:d-carrier}) and constant on the $P$-classes. For a declared class of functions $\mathcal V$, the set of such features is
\[
 \mathcal V\cap\mathcal A(R)\cap\mathcal A(P).
\]
\end{definition}

For a finite table and a linear space of features, this set is computed explicitly.

\begin{lemma}[Invariant part of a finite table]
\label{ltint:p06:invariant-part}
On a finite table, let $B$ be the matrix of basis columns of the features, and let $C_X$ be the matrix of differences over the pairs with equal $X$.
\begin{enumerate}
\item For a linear space of features, the invariant part equals
\[
 B\ker\left(\begin{bmatrix}C_R\\C_P\end{bmatrix}B\right).
\]
\item Its dimension equals the number of columns of $B$ minus the rank of the stacked matrix after multiplication by $B$.
\item If $K_R\subseteq K_P$, the condition on $C_R$ follows from the condition on $C_P$.
\item For a complete structural classifier $I$ and all functions of it, one takes the functions of the class with respect to $K_I\vee K_R\vee K_P$, where $\vee$ is the least equivalence containing the given relations.
\end{enumerate}
\end{lemma}
\begin{proof}
\textit{Items~1--3.} A feature $Bc$ is constant on the classes of the relation $K_X$ if and only if $C_XBc=0$. This gives Item~1. Item~2 is the equality of the dimension of the kernel and the rank, since the basis columns of $B$ are linearly independent. If $K_R\subseteq K_P$, each pair with equal $R$ has equal $P$, which gives Item~3.

\textit{Item~4.} Constancy with respect to each relation is equivalent to constancy along chains of their union. The indicators of the components form a basis. For a restricted class of functions we take the corresponding intersection. For a joint classifier we first construct the tuple (the intersection of kernels) and then join the relations.
\end{proof}

For a linked action, the complete invariant of the diagram is used, and not independent orbits of the separate parts.

Sufficiency of a system of features means that the signature is recovered from it. The following proposition gives a criterion of sufficiency and divides the components of the features into four roles according to their contribution to distinguishing pairs with different signatures.

\begin{proposition}[Sufficiency and informational roles]
\label{ltint:p06:g6-17}
\begin{enumerate}
\item An accessible system $I$ is sufficient for recovering $P$ exactly if and only if
\[
 K_R\subseteq K_I\subseteq K_P
 \quad\Longleftrightarrow\quad
 \mathcal A(P)\subseteq\mathcal A(I)\subseteq\mathcal A(R).
\]
\item On a finite $D$, let the number of distinct values of $R$ within each value $p$ be $n_p$. Then the number of intermediate factors up to renaming equals $\prod_p\operatorname{Bell}(n_p)$.
\end{enumerate}
\label{ltint:p06:g6-18}
For a fixed catalog of jointly accessible components, we denote by $\Delta_P$ the pairs with different $P$, and by $\Delta_i$ the pairs from $\Delta_P$ separated by the component $i$.
\begin{enumerate}\setcounter{enumi}{2}
\item A tuple is sufficient if and only if the union of its $\Delta_i$ equals $\Delta_P$.
\item For nonconstant $P$ and a sufficient complete catalog, each component belongs to exactly one role:
\begin{enumerate}
\item \emph{self-sufficient}: $\Delta_i=\Delta_P$;
\item a \emph{participant of a minimal cover} consisting of two or more components;
\item \emph{redundant} relative to the catalog: it separates a pair but belongs to no minimal cover;
\item \emph{empty}: $\Delta_i=\varnothing$.
\end{enumerate}
\end{enumerate}
\end{proposition}
\begin{proof}
\textit{Items~1 and~2.} The interval of kernels follows from Theorem~\ref{p03b:b2-2}; the intermediate partition is chosen independently within each $P$-class of values of $R$.

\textit{Item~3.} A cover of the distinguishing pairs is the same criterion of sufficiency.

\textit{Item~4.} If one component covers everything, a minimal mixed cover cannot contain it; in a minimal cover each participant separates at least one required pair. This gives the disjoint cases. Monotonicity refers to the cover, and not to physical interventions. For a finite table of linear features with basis $B$, a nonzero difference of rows on each required pair is sufficient: the coefficients that do not separate a pair form a proper hyperplane, and a finite union of them does not fill the whole space.
\end{proof}

If the catalog is insufficient, the uncovered pairs are noted first; if $P$ is constant, there is nothing to distinguish.

\begin{example}
For $P=s$ and $R=I=(s,t)$ the carrier is sufficient but not invariant: it keeps the superfluous coordinate $t$. For independent signs $a,b$ and $P=ab$ both components are jointly sufficient, although the invariant functions of each separately are constant.
\end{example}

The existence of a separating linear combination does not prove that it is computed by a separate port. For a functional realization one checks the actual operation, its inputs and the transmission of the value on the declared domain; Appendix~\ref{p06:appendix} specializes all twelve families of invariants of Theorem~\ref{p03b:b2-5}.

If a record is formed, traced and invariant, and the substitution at a common recipient separates the classes, then the record uniquely determines the signature.

\begin{corollary}[Uniqueness of a traced record]
\label{ltint:p06:g6-19}
At a fixed site and boundary, let $J$ be formed and traced, and let $P(x)=P(y)$ imply $J(x)=J(y)$. For each pair of distinct $P$ let there exist a separating use at a common recipient with the same remaining arguments, where the substitution of the record of each donor is admissible and gives an independently specified correct answer. Then
\[
 P(x)=P(y)\quad\Longleftrightarrow\quad J(x)=J(y).
\]
\end{corollary}
\begin{proof}
The direct implication is given. For equal records at one recipient, the arguments of one reader coincide, and hence the answers coincide. For distinct $P$ this contradicts the separating trial.
\end{proof}

Accessibility of $J$ through the complete $R$ follows, under natural exactness, from the information criterion. A physical role requires the history of the record. Corollary~\ref{p07:t06b} applies to the target $f(S(y),c)$, where the preserved arguments of the recipient enter through $c$. If a mixed target depends on the role of the recipient transmitted at the same boundary, a separate trial is required. If the role lies in the residual and its influence is necessary, a zero residual budget is incompatible with such influence on this mixed domain. If the role is included in $H$, the role of the donor is transferred. Without invariance the record may include a superfluous $t$. Without a transmission experiment, an injective record $J=P=uv$ is compatible with insensitivity to the sign in $h^2uvw$.

\subsubsection{Trial of the output record and of the transport}
\label{ltint:p06:output-test}
The preceding criteria concern the responses and the previously formed record at the input of the recipient. Separately, we define the trial of the record at the output of an actual segment and of its transport between sites. The trial of a record compares what the actual segment has recorded after the substitution with the verified record of the class that should result according to the constructor.

\begin{definition}[Trial of a record]
\label{ltint:p06:g6-20}
Denote by $J_{i,\zeta}(s)$ the verified record of the class $s$ at the site $i$ and the boundary $\zeta$. For a constructor $f$ we specify an actual segment $F$, the input sites and boundary $\zeta_1$, the output site $j$ and boundary $\zeta_2$, compatible mixed tuples and an independent target $s_*=f(s'_1,\ldots,s'_r)$. In the target, the affected roles are taken from the donor, the other roles from the recipient, and inseparable roles jointly. For an admissible substitution and a defined target we require
\[
 J^{\rm act}_{j,\zeta_2}(F(z_{\rm mix}))=J_{j,\zeta_2}(s_*).
\]
Here
\begin{itemize}
\item $z_{\rm mix}$ is the mixed input tuple after the substitution;
\item $J^{\rm act}$ is a previously specified physical readout of the output group, and not a decoding from the response.
\end{itemize}
The undefinedness of the constructor is checked separately; a physical failure is not equal to $\bot$. For entire blocks this is the trial of Subsection~\ref{p06:trials}, with the output of $F$ together with the readout. For a component substitution, its own admissible domain is preserved.

For the transport of a single class $s$ between two causally ordered sites and boundaries, we substitute $J_{i,\zeta_1}(s)$ and require $J^{\rm act}_{j,\zeta_2}=J_{j,\zeta_2}(s)$ after the standard segment for all given compatible arguments. When the type changes, the given operation on classes is checked. A numerical bijection of codes does not certify an actual path.
\end{definition}
\begin{remark}
\label{ltint:p06:record-vs-reaction}
Equality of responses does not imply equality of the record. For the natural $h=uv$, the output $o=h+(uv-h)/4$ equals $h$. After the substitution $h\gets t=-uv$ we obtain $o=t/2$: the reader of the sign responds correctly, but $o\ne t$, that is, the record is not equal to the natural code. Success of the record trial means equality only on the declared mixed tuples. Closure of histories, all constructors and types remain the task of Chapter~\ref{sec:ltint-homomorphism} on the homomorphism.
\end{remark}

In the general setting of Chapter~\ref{p03b:chapter}, the invariant carrier of a joint object may be a functional ensemble (Definition~\ref{p03b:alg-ensemble}). It is not identified with the object itself: its origin, its admissible change and its reading are proved separately. If a change of one copy is compensated by another, the subject of the causal comparison is an admissible joint group that preserves the remaining independent live data.

For such a group, participation is verified by a directed contrast: the substitution of two different donors must shift the response in the same direction in which the signature shifts.

\begin{proposition}[Directed joint causal contrast]\label{p06:alg-A8}
Consider two admissible donor replacements of previously formed groups with the other independent operands preserved. Let $d^{\rm lang}=P_t-P_s$, $\gamma=\|d^{\rm lang}\|>0$, $d=Q_t-Q_s$, and let the errors of the two responses be bounded by $e_t,e_s$.
\begin{enumerate}
\item The inequalities
\[
 \|d-d^{\rm lang}\|\leq e_t+e_s,\quad
 \|d\|\geq\gamma-e_t-e_s,\quad
 \langle d,d^{\rm lang}\rangle\geq\gamma(\gamma-e_t-e_s).
\]
hold.
\item For $e_t+e_s<\gamma$, the causal participation of the changed collection in the required direction is established.
\item On a fixed measure of required comparisons,
\[
 \Pr\{\langle d,d^{\rm lang}\rangle\leq0\}
 \leq\Pr\{\gamma<\tau\}+D_{\rm pair}/\tau^2,\qquad
 D_{\rm pair}\leq2\mathbb E(e_s^2+e_t^2).
\]
\end{enumerate}
Here
\begin{itemize}
\item $P_s,P_t$ are the signatures of the two donors, and $Q_s,Q_t$ are the responses of the recipient after the corresponding replacements;
\item $D_{\rm pair}=\mathbb E\|d-d^{\rm lang}\|^2$, $\tau>0$.
\end{itemize}
\end{proposition}
\begin{proof}
The inequalities of Item~1 follow from the triangle inequality and the Cauchy--Schwarz inequality, and Item~2 follows from the last of them. The estimate of Item~3 is Markov's inequality on the event $\|d-d^{\rm lang}\|^2\geq\gamma^2$.
\end{proof}

The conclusion concerns the joint reading, and not the necessity of each copy. It does not replace the verification of physical admissibility and of origin. Conditional relevance from Chapter~\ref{c4:chapter} gives an independent basis for such a contrast, but does not itself certify the causal substitution.

Mixed trials can be estimated through natural supports if the mixed measure can be coupled with a natural one and a bound on the difference of responses is known on each pair.

\begin{proposition}[Comparison of the mixed and the natural law]\label{p06:alg-C5}
Let $\nu_M$ be a fixed measure of mixed trials, let $\nu_N$ be the measure of actual natural supports, $\nu_N'\leq c\nu_N$, and let $\kappa$ be a coupling of $\nu_M,\nu_N'$ on compatible recipients with a single independently specified target signature $P_s$. If on each pair $\|Q_M(z)-Q_N(z^0)\|\leq B(z,z^0)$, then
\begin{equation}\label{p06:alg-C6}
 \sqrt{D_M}\leq\sqrt{cD_N}+\sqrt{\mathbb E_\kappa B^2},
 \quad D_i=\mathbb E_{\nu_i}\|Q_i-P_s\|^2 .
\end{equation}
Here $Q_M(z)$ and $Q_N(z^0)$ are the responses at the mixed state $z$ and at the natural support $z^0$.
\end{proposition}
\begin{proof}
The triangle inequality in $L^2(\kappa)$ and domination of the natural support.
\end{proof}

For an observable probabilistic law, $D_N\leq2L_N$ holds for the corresponding natural weights; for a composite signature, its actual repetitions and the weights of the contexts are taken into account. If the coupling covers only a part of the catalog, we estimate this part and separately add the uncovered mass for a normalized loss of at most one. No substitution of the original measure of mixed trials is performed. In particular, physical closeness of the supports is not required: what matters is the difference of the complete response of the actual recipient.

\subsection{Complete live boundary and finite trials of proper groups}
\label{p06:trials}

Admissibility and transport of interventions are specified by Definitions~\ref{ltint:p00:f11} and~\ref{ltint:p00:f12}, and the transport of a joint law by Theorem~\ref{ltint:p00:src:a09:thm:joint}. Here the conditions of physical trials and of semantic equivalence are added to them. Definition~\ref{ltint:p06:mixing} introduces the mixing of port vectors and proper groups, Definition~\ref{ltint:p06:g6-21} the profile of a trial, and Definition~\ref{ltint:p06:preconditions} its preconditions. Theorem~\ref{ltint:p06:g6-22} gives an exact finite criterion for selecting proper groups. Then we consider the joint support of donors (Remark~\ref{ltint:p06:donor-support}), consistent overlapping mixing (Theorem~\ref{p06:alg-F1}), probabilistic natural closure (Proposition~\ref{p06:alg-E13}) and the finite certificate of a mandatory profile (Proposition~\ref{p06:alg-G11}).

We now separate the conditions of applicability from the localization problem itself. The trials are conducted for physical ports, and not for arbitrary coordinates of decoded meaning. In a trial, some blocks are taken from the donor and the others from the recipient, and the answer is compared with a previously specified target. The following definition specifies this operation.

\begin{definition}[Mixing and a proper group]
\label{ltint:p06:mixing}
Let $I$ be a finite set of physical replacement blocks at the boundary $\zeta$, $n=|I|$. Each block contains a variable argument of the source; one physical address is changed once, and forcibly consistent copies enter one block. Constant quantities and external conditions do not increase $n$.

For port vectors $a,v$ and a group $g\subseteq I$, the \emph{mixing} is the vector
\[
 ([a,v]_g)_i=\begin{cases}
 a_i,&i\in g,\\
 v_i,&i\notin g.
 \end{cases}
\]
Here $a$ is the donor and $v$ is the recipient. A group is \emph{proper} if $\varnothing\ne g\ne I$; its \emph{cost} equals $|g|$. The full group $I$ serves as a control.
\end{definition}

\begin{example}
Let $I=\{1,2,3\}$, let the donor be $a=(a_1,a_2,a_3)$ and the recipient $v=(v_1,v_2,v_3)$. For $g=\{1,3\}$ the mixing is $[a,v]_g=(a_1,v_2,a_3)$: the blocks of the group are taken from the donor, and the others from the recipient. The group $\{1,3\}$ is proper and has cost~2. The full group gives $[a,v]_I=a$ and serves as a control.
\end{example}

The profile of a trial fixes all the data of the experiment before the check: which rows are mandatory, which targets the mixed inputs have, which pairs must be distinguished and which groups are admitted. This prevents the selection of groups from being fitted to the obtained answers.

\begin{definition}[Profile of a trial]
\label{ltint:p06:g6-21}
Let $I$ be the set of physical blocks of Definition~\ref{ltint:p06:mixing}. The mandatory rows of the trial have the form
\begin{equation}\label{p06:trial}
 r=(b,a,v,t),\qquad F_b([a,v]_g)=t .
\end{equation}
Here:
\begin{itemize}
\item $b$ denotes the unchanged arguments of the experiment, the context and the address of the continuation;
\item $F_b$ is the actual continuation of the computation;
\item $t$ is an independently specified external observation of the mixed tuple: the affected roles are those of the donor, the other roles those of the recipient;
\item $\Delta$ is the family of sets of distinguishing blocks for the mandatory informational comparisons;
\item $C$ is a separate set of admitted groups.
\end{itemize}
The \emph{profile of a trial} unites candidates with the same physical labeling, donor domain, table of rows, targets, mandatory pairs and common conditions. All the data are fixed before $F_b$ is checked. Several profiles of one site are admissible; a change of the role, the target or the mandatory pairs requires a separate profile. We denote the family of declared profiles by $\mathcal P$.
\end{definition}

For a common role, its value is substituted in full. For example, for the read $h\cdot h\cdot w$ from a single port, the substitution $t_0$ gives $t_0^2w$; such a context by itself does not separate the sign.

A trial of a profile makes sense only when the natural correspondence has already been established and the table of rows covers all classes of the site. These requirements are checked before the criterion is applied.

\begin{definition}[Preconditions of a profile]
\label{ltint:p06:preconditions}
A profile satisfies the \emph{preconditions} if the following requirements are met.
\begin{enumerate}
\item The natural correspondence of Proposition~\ref{ltint:p06:g6-11}, the address of the actual act and the admissibility of consistent interventions in the sense of Subsection~\ref{p03b:b6} are established. For a previously formed record, its history, its transport and the conditions of Corollary~\ref{ltint:p06:g6-19} are additionally required.
\item For each donor and each applicable context a recipient exists. Distinct classes of the site are separated by at least one use at a common recipient with the same remaining arguments. All classes of the site are covered, and there are at least two of them. The columns are brought to a single signature of type together with definedness.
\item The mandatory informational pairs determine $\Delta$; equality of the ports of the group on such a pair with the same remaining inputs is forbidden. If $\varnothing\in\Delta$, the profile has no solutions.
\end{enumerate}
\end{definition}

The undefinedness $\bot$ of the language, the inadmissibility of a physical input and the absence of data are distinguished. For a complete catalog, a failure is either known in advance or is determined by $(b,z)$ and differs from $\bot$ and from any admissible $t$. Tolerances that depend on the origin of the experiment or of the group are stored in the profile and in $C$. Equality~\eqref{p06:trial} does not prove the preconditions. Selecting a subtable by successful answers is forbidden.

A proper group $g$ is called a \emph{witness} of a profile if $g\in C$, the group intersects every set from $\Delta$, and equality~\eqref{p06:trial} holds on each mandatory row. The following theorem reduces the verification of this property to a finite set of conditions on the intersections of the group with the sets of differences of the rows.

\begin{theorem}[Exact selection under arbitrary compatibilities]
\label{ltint:p06:g6-22}
Let the profile be fully specified and the preconditions verified. Denote by
\[
 D_r=\{i\in I:a_i\ne v_i\}
\]
the set of differences in the row $r=(b,a,v,t)$. Then a proper group $g$ is a witness of the given profile exactly under the following conditions:
\begin{align}
 &g\cap d\ne\varnothing &&(d\in\Delta), \label{p06:hit}\\
 &g\cap D_r\ne H &&(H\subseteq D_r,\ F_b([a,v]_H)\ne t),\label{p06:forbid}\\
 &g\in C,\quad 0<|g|<n. \label{p06:proper}
\end{align}
Condition~\eqref{p06:forbid} for each forbidden row is equivalent to the requirement that some index of $H$ lie outside $g$ or some index of $D_r\setminus H$ enter $g$.
\end{theorem}
\begin{proof}
Condition~\eqref{p06:hit} is the cover of the distinguishing pairs by Proposition~\ref{ltint:p06:g6-17}. On $I\setminus D_r$ the mixing does not depend on the group, and therefore
\[
 [a,v]_g=[a,v]_{g\cap D_r}.
\]
In particular, a single error in a row forbids exactly all the groups with the given intersection. Conversely, each error belongs to one of these intersections. In the absence of errors, the correct columns establish the required correspondence of classes. Intersection with $C$ and removal of the empty and the full group complete the selection. For $D_r=\varnothing$ an error forbids all groups.
\end{proof}

Distinguishing sets and the exclusion of rows of a truth table are known finite criteria; the first is also used in the theory of reducts of information systems~\cite{p06-pawlak2007,p06-yao2009}. The historical source of the discernibility method, Skowron and Rauszer, is cited in the exposition of Yao and Zhao~\cite[Sec.~3.2]{p06-yao2009}; this exposition is used here. Conditions~\eqref{p06:forbid} have both signs, and therefore in the general case they cannot be replaced by the ordinary problem of intersecting all the sets. Unlike a purely informational cover, adding a port may violate the correctness of the actual answer. For incomplete data, the bounds of Subsection~\ref{p06:count} are used.

For the mixed input to coincide with the natural input of the donor, the entire retained part of the state must coincide for the donor and the recipient. The following remark estimates what mass of such coincidences can be obtained.

\begin{remark}[Joint support of donors]
\label{ltint:p06:donor-support}
On a fixed type, let $\nu_{s,u},\nu_{t,u}$ be the conditional laws of the complete retained state $B$ for two required joint values $s,t$ and common roles $u$. When both marginal laws are preserved, the maximal mass of coinciding $B$ equals
\begin{equation}\label{p06:alg-G6}
 c_{s,t,u}=1-\operatorname{TV}(\nu_{s,u},\nu_{t,u})
 =\sum_b\min(\nu_{s,u}(b),\nu_{t,u}(b)).
\end{equation}
Here $\operatorname{TV}$ is the total variation distance. This is the diagonal common mass of the maximal coupling. Additional admissibility constraints may reduce it; then the maximum equals the maximal flow between the actual donor and receiving rows with the given masses and admissible edges. When $B$ is equal, a joint admissible replacement gives the natural complete input of the donor.

For a free choice of a donor of the required class, a natural support for each recipient with fixed common data exists if and only if $\operatorname{supp}\nu_{t,u}\subseteq\operatorname{supp}\nu_{s,u}$ and there is an allowed pair with coinciding $B$ for each recipient. When all pairs coinciding in $B$ are accessible, the condition on the supports is sufficient; for both directions of change, equality of the supports is required, and not equality of the distributions. This is not preservation of a prescribed marginal of donors. For a fixed measure $\lambda(s,t,u)$ of pairs of classes and contexts, the maximal common mass without additional constraints equals $1-\mathbb E_\lambda\operatorname{TV}(\nu_{s,u},\nu_{t,u})$. This is a cover by natural coincidences, and not a bound on all successful substitutions.

When an already admissible group is extended to $A'$, the remaining data $B'$ are a projection of $B$. Then TV and $I(S;B'|U)$ do not increase, and the necessary share of $I(S;Y|B',U)$ does not decrease under the same sufficiency condition as in Chapter~\ref{c4:chapter}. The cost of execution need not decrease. On a comparable admissible mass with marginals bounded by $c_d,c_r$ multiples of the natural measure, the squared error of the pairwise contrast does not exceed $4(c_d+c_r)L_N$, and the error of the mixed answer under exact natural coincidence does not exceed $2c_dL_N$. For fixed mandatory pairs they cannot be replaced by an optimal coupling.
\end{remark}

If the groups overlap, they may be taken from different natural donors. The following theorem indicates when such composite mixing gives the complete state of some natural configuration.

\begin{theorem}[Consistent overlapping mixing]\label{p06:alg-F1}
Let $\Omega$ be a natural finite catalog of complete configurations with an independently specified joint label. On the complete live interface, $Z_v(x)=G_v(x|_{A_v},b)$. The admissible groups $G_j$ cover all the live ports, including the unchanged group of the recipient $G_0$. For each group we choose a natural donor $x^{(j)}$ and $B_j\supseteq\bigcup_{v\in G_j}A_v$; the donor for $G_0$ is the recipient itself. A common physical port is changed at most once in a consistent manner, and all the donors have the same $b$. If the assignments coincide on all $B_j\cap B_l$, extend to a natural $x^*$ of positive mass with the required joint label, and the substitution is actually admissible, then its complete result equals $Z(x^*)$.

Here
\begin{itemize}
\item $b$ denotes the common unchanged data;
\item $A_v$ is the proved domain of actual dependencies of the port $v$;
\item $G_v$ is the map that computes the port $v$ from this domain and the common data.
\end{itemize}
\end{theorem}
\begin{proof}
The proof is given in Appendix~\ref{p06:alg-coverage-proof}.
\end{proof}

If the support is given by a product of nonnegative factors $\prod_\alpha\psi_\alpha(x|_{V_\alpha})$, it suffices that each factor be covered by a single consistent domain $B_j$ with a positive donor value, or be checked on the glued assignment. This is not independence of the marginals; a single hidden parse does not guarantee the required joint probabilistic law of the text. Hidden labeling does not become a physical argument. If each subsequent actual act preserves the same contract, then by induction the entire history has natural supports. The next act uses the actually obtained result, and not a new reference representation.

When the mixed complete states are only close to the natural ones in law, the error of the mixed answer can be estimated through the error of the natural one and a measure of the discrepancy of the laws.

\begin{proposition}[Probabilistic natural closure]\label{p06:alg-E13}
\begin{enumerate}
\item If the measure of mixed complete states with labels and recipients satisfies $\nu_M\leq c\nu_N$, then $D_M\leq cD_N\leq2cL_N$.
\item Let the marginal of the label and of the recipient be common, $\nu_N'\leq c\nu_N$, and let the mean conditional TV of the complete states equal $\delta$. Then the maximal conditional coupling gives $\Pr_\kappa(z_M\ne z_N)=\delta$ and
\[
 B_{\rm act}=\mathbb E_\kappa\|Q_M-Q_N\|^2\leq d_Q^2\delta .
\]
\item For a normalized loss in $[0,1]$, directly $D_M\leq cD_N+\delta$ (in this formula the $D_i$ are normalized).
\end{enumerate}
Here $d_Q$ is the diameter of the set of responses.
\end{proposition}
\begin{proof}
On the coupling pairs with coinciding states, a fixed action or its conditional kernel coincides; on the others the difference does not exceed the diameter $d_Q$.
\end{proof}

A coupling does not create a physical operation.

\begin{remark}[Protocol for assembling common data]
For an actual protocol for assembling the common data $U_0$ and the already formed groups $A_i$, it suffices to use their joint natural conditional law $P(U_0|s)\prod_iP(A_i|s,U_0,A_{<i})$ and one and the same verified assembly function. If the actual protocol uses independent conditional marginals, then
\begin{equation}\label{p06:alg-E14}
 {\rm TC}=\mathbb E_{s,U_0} D_{\rm KL}\!\left(P_{A_1,\ldots,A_k|s,U_0}\,\middle\|\,\prod_iP_{A_i|s,U_0}\right)
 =\sum_i I(A_i;A_{<i}|S,U_0),\qquad
 \delta\leq\sqrt{{\rm TC}/2}
\end{equation}
when the marginal $(s,U_0)$ coincides, by the chain rule for KL, Pinsker's inequality and the contraction of TV. Here ${\rm TC}$ is the total correlation of the groups for fixed $s,U_0$. The inadmissible mass is accounted for separately, and is not removed by renormalization. For an exact natural law, the diagonal coupling gives $B_{\rm act}=0$ precisely for this coupling, and not for an arbitrary prescribed pair.
\end{remark}

For each mandatory row, the natural states of the required format (Definition~\ref{p03b:alg-joint}) can be listed in advance. Then the groups whose mixing coincides with one of them are specified by explicit intervals.

\begin{proposition}[Finite certificate of a mandatory profile]\label{p06:alg-G11}
For each fixed row $r=(b,a,v,t)$ of the trials of Theorem~\ref{ltint:p06:g6-22}, let $\mathcal N_r$ be the natural complete states of the same format with the required independent label and common data. On the physical blocks $I$ we put $L_{r,n}=\{i:n_i\ne v_i\}$, $U_{r,n}=\{i:n_i\ne a_i\}$ for $n\in\mathcal N_r$.
\begin{enumerate}
\item The equality $[a,v]_g=n$ is equivalent to $L_{r,n}\subseteq g\subseteq I\setminus U_{r,n}$.
\item The family of groups with a natural witness on each mandatory row equals
\[
 \mathcal G_{\rm nat}
 =C\cap\bigcap_{d\in\Delta}\{g:g\cap d\ne\varnothing\}
 \cap\bigcap_r\bigcup_{n\in\mathcal N_r}
       \{g:L_{r,n}\subseteq g\subseteq I\setminus U_{r,n}\}.
\]
\end{enumerate}
If a proper group is required, $0<|g|<|I|$ is retained.
\end{proposition}
\begin{proof}
This is a direct coordinatewise check: outside $g$ the value equals $v_i$, inside it equals $a_i$. Item~2 follows from Item~1.
\end{proof}

All the former $C,\Delta$ and mandatory rows are unchanged. For nonzero tolerances, the exact equalities of coordinates cannot be replaced by thresholds without a separate physical estimate. For the complete signature, the corresponding certificates are intersected, with a separate check of compatibility of the physical groups and transitions. An empty family means the absence of precisely such a natural certificate, and not the impossibility of a functional reading. Other, already proved bounds of the complete reader are possible. At a later complete boundary, one checks the actually computed mixed state or an operator-proved factor preserved by the subsequent action; the interval formula for the original $g$ is not automatically transferred there. For recursive use, an actual lift of the next action is required, and not a substitution of a reference output.

\subsection{Existence criterion and exact size of a group}
\label{p06:minimal}

The minimal cardinality of an admissible satisfying configuration and its invariance under consistent transport are given by Definition~\ref{ltint:p00:src:a09:def:mincard} and Theorem~\ref{ltint:p00:src:a09:thm:mincard}. The following criterion establishes the family of admissible replacements specific to a semantic carrier.

We decompose the problem into independently replaceable parts of the natural tables. This is not an assumption of statistical independence of the ports: the decomposition is built from the admissible combinations of values. Definitions~\ref{ltint:p06:g6-23} and~\ref{ltint:p06:closed-mask} introduce working groups and closed masks, and Lemma~\ref{p06:atoms} decomposes the set of blocks into atoms. Theorem~\ref{ltint:p06:g6-24} reduces the question of the existence of a proper group to local trials in the atoms, and Theorem~\ref{ltint:p06:g6-27} gives the exact minimal size of a group. Propositions~\ref{ltint:p06:g6-28} and~\ref{ltint:p06:g6-29} indicate when the answers on mixed inputs follow from natural traces.

\subsubsection{Atoms of joint replaceability}
The minimal size is sought among the groups that pass the trial without regard to the list of admitted groups $C$; the restriction $C$ is applied at the end.

\begin{definition}[Working group]
\label{ltint:p06:g6-23}
Let the full control $I$ pass all rows and let its inputs be admissible, and let each set from $\Delta$ be nonempty. A group is called \emph{working} if it passes~\eqref{p06:hit} and~\eqref{p06:forbid} before $C$ is applied.
\end{definition}

The full group is working. The empty group is excluded by a nonempty family $\Delta$ or by two rows with identical $b,v$ and different $t$, which exist by the preconditions. We require $n\ge1$.

Some blocks cannot be replaced separately. For example, two copies of one value must change together, since otherwise the mixed input does not occur among the admissible ones. A closed mask is a set of blocks that can be taken from one admissible vector while the remaining blocks are taken from another, without leaving the set of admissible vectors.

\begin{definition}[Layers of recipients and a closed mask]
\label{ltint:p06:closed-mask}
For each fixed $(b,a,t)$ we take the set $V_{b,a,t}$ of recipients from the table and add the control vector $a$. Adding the row $(b,a,a,t)$ does not change the result of any mask and is not used to justify the cover of donors.

A mask $B\subseteq I$ is called \emph{closed} if, simultaneously for all these sets,
\begin{equation}\label{p06:closed}
 u,v\in V_{b,a,t}\quad\Longrightarrow\quad
 [u,v]_B\in V_{b,a,t}.
\end{equation}
\end{definition}

For a full product of pairs, for each context one may take the set of attained states in this context. In the general case the layers over $(b,a,t)$ are retained.

\begin{lemma}[The finest common partition]
\label{p06:atoms}
\begin{enumerate}
\item The closed masks form a Boolean algebra on $I$.
\item Its minimal nonempty elements $A_1,\ldots,A_m$, called \emph{atoms}, partition $I$.
\item Each $V_{b,a,t}$ equals the product of its projections onto the atoms.
\item This is the finest common partition with this property.
\end{enumerate}
\end{lemma}
\begin{proof}
\textit{Item~1.} The empty and the full masks are closed. Interchanging $u,v$ gives the complement. For two closed masks
\[
 [[u,v]_B,v]_C=[u,v]_{B\cap C},
\]
whence the closedness of the intersection and of the union.

\textit{Item~2.} The intersection of all closed masks containing a given index consists of the indices inseparable from it; such equivalence classes give the atoms. Any union of them is closed.

\textit{Item~3.} To assemble an arbitrary tuple of projections, we start with any element of the nonempty $V_{b,a,t}$ and successively insert the required atoms from witness vectors. By~\eqref{p06:closed} each step stays in the same set.

\textit{Item~4.} Each block of any decomposition into a product is closed, and hence is a union of atoms.
\end{proof}

\begin{example}
Let $I=\{1,2,3\}$, let blocks 1 and 2 carry copies of one sign, and let block 3 be an independent sign, so that each set $V_{b,a,t}$ together with the control vector equals $\{(x,x,y):x,y\in\{-1,1\}\}$. The mask $\{1\}$ is not closed: mixing the vectors $(1,1,1)$ and $(-1,-1,1)$ by it gives $(1,-1,1)\notin V_{b,a,t}$. The masks $\varnothing$, $\{1,2\}$, $\{3\}$ and $I$ are closed, and the atoms are $\{1,2\}$ and $\{3\}$.
\end{example}

For a single table this is the known decomposition of a finite relation into prime factors: Proposition 10 of the work of Olteanu, Koch and Antova~\cite{p06-olteanu2008}, and the multivalued dependency criterion of Fagin~\cite{p06-fagin1977}. Here a single partition of several layers is required, without mixing donors and targets. An atom is determined by the compatibility of natural values, but the cost is measured by the original physical blocks: inside an atom there may be several separately replaceable ports.

\subsubsection{Local trials}
The atoms make it possible to check the reduction of a group in each atom separately, keeping in the group all the ports outside it. A local solution in an atom $A$ is the part of the atom that suffices to take from the donor when all the blocks outside $A$ are taken from the donor.

\begin{definition}[Local solutions and cost]
\label{ltint:p06:local}
For an atom $A$ denote by $L_A$ the set of $S\subseteq A$ satisfying two conditions:
\begin{enumerate}
\item $(I\setminus A)\cup S$ intersects each $d\in\Delta$; equivalently, $S$ intersects each $d\in\Delta$ contained entirely in $A$;
\item on each row~\eqref{p06:trial} where $v=a$ outside $A$, $F_b([a,v]_S)=t$ holds.
\end{enumerate}
The elements of $L_A$ are called \emph{local solutions} in the atom $A$. Since the full control succeeds, $A\in L_A$. We define
\[
 \ell_A=\min_{S\in L_A}|S|,\qquad
 k_*=\min_{g\ \text{working}}|g|.
\]
In the second minimum the control $I$ is allowed.
\end{definition}

Working groups can be extended by entire closed parts: if a group passes the trial, then after a closed mask is added to it, it still passes it. This property is used below in Proposition~\ref{ltint:p06:g6-26} and Theorem~\ref{ltint:p06:g6-27}.

\begin{lemma}[Restoration of entire closed parts]
\label{ltint:p06:restore}
If a group $g$ is working and a mask $B$ is closed, then the group $g\cup B$ is working.
\end{lemma}
\begin{proof}
For each row we introduce $v'=[a,v]_B$. For the same $b,a,t$ it is an original or a control row. We have
\[
 [a,v]_{g\cup B}=[a,v']_g .
\]
The answer equals $t$, and the cover is preserved when the group is enlarged.
\end{proof}

\begin{theorem}[Existence criterion for a proper group]
\label{ltint:p06:g6-24}
Under the conditions of Definitions~\ref{ltint:p06:g6-23} and~\ref{ltint:p06:closed-mask}, the following holds.
\begin{enumerate}
\item For each atom $A$
\[
 \{g\cap A:g\ \text{working}\}=L_A.
\]
\item A nonempty proper working group exists if and only if $\ell_A<|A|$ for at least one atom.
\end{enumerate}
\end{theorem}
\begin{proof}
\textit{Item~1.} If $g$ is working, then on the rows with $v=a$ outside $A$ the mixing by $g$ coincides with the mixing by $g\cap A$. Both local conditions hold. Conversely, for $S\in L_A$ we put $g=(I\setminus A)\cup S$ and $v'=[a,v]_{I\setminus A}$. This is an admissible recipient in the same layer by~\eqref{p06:closed}, coinciding with $a$ outside $A$. Therefore
\[
 [a,v]_g=[a,v']_S
\]
and the second local condition ensures the correct answer. The first gives the cover. Thus each local variant extends to a working group.

\textit{Item~2.} A proper group omits at least one port of some atom. If such a local reduction is possible, the extension constructed in Item~1 is smaller than $I$ and is nonempty by the precondition.
\end{proof}

\begin{corollary}[Bounds on the minimal size]
\label{ltint:p06:g6-25}
Under the same conditions
\begin{enumerate}
\item the inequalities
\begin{equation}\label{p06:bounds}
 \sum_A\ell_A\ \le k_*\ \le\
 n-\max_A(|A|-\ell_A);
\end{equation}
hold;
\item for the existence criterion it suffices to check at most $\sum_A(2^{|A|}-1)$ variants of reduction besides the control.
\end{enumerate}
\end{corollary}
\begin{proof}
\textit{Item~1.} The atoms partition $I$, and each projection of a working group has size at least $\ell_A$. This is the lower bound. A local variant that achieves the largest saving $|A|-\ell_A$ extends to a working group by restoring all the other atoms. This is the upper bound.

\textit{Item~2.} In each atom the proper subsets are checked, which gives the number of variants.
\end{proof}

The last number does not estimate the time for checking rows, constructing atoms or the original conditions. For a single atom there may be no saving in enumeration. In the search for circuits with provable guarantees, Hadad, Katz and Bassan derive monotonicity of the circuit faithfulness predicate under inclusion of the input domain in the domain of interventions, and closedness of the activation space under joining of partial activations~\cite[Proposition~5]{p06-hadad2026}. Lemma~\ref{ltint:p06:restore} is based on a close principle of restoring admissible states; however, in our setting closedness is required only in each layer $(b,a,t)$ and only for unions of atoms. Therefore the comparison requires fixing the set of admissible perturbations: restoration of separate ports inside an atom need not preserve admissibility. The property proved refers to entire atoms.

\begin{proposition}[Restricted catalog and the rectangular case]
\label{ltint:p06:g6-26}
\begin{enumerate}
\item Under the restriction $C$, the local existence criterion remains exact if each allowed proper solution can be extended, by restoring entire atoms, to every still proper group of this form, and in the local trial the membership of the extension in $C$ is checked.
\item Let all atoms be singletons, let the trials form the full product of natural pairs in each context, and let the informational comparisons refer to these same complete signatures on the common product. Then exactly the \emph{essential} coordinates are mandatory: those whose single change on the natural domain changes the required signature in at least one context.
\end{enumerate}
\end{proposition}
\begin{proof}
\textit{Item~1.} We use the projection of any allowed solution onto the atom with a reduction and the restoration of all the other atoms; the converse implication follows directly from Theorem~\ref{ltint:p06:g6-24}.

\textit{Item~2.} Omitting an essential coordinate is forbidden by a distinguishing natural pair. The inessential coordinates can be changed successively in an arbitrary natural intermediate state without changing the answer.
\end{proof}

In the rectangular case the conclusion agrees with global sufficiency on the full Boolean cube~\cite{p06-bassan2024}; restrictions on the domain are essential for abductive explanations~\cite{p06-cooper2024}. For an arbitrary $C$, a prohibition of the restored group does not exclude a joint reduction. With additional intercontext informational comparisons, the full condition~\eqref{p06:hit} is retained.

\subsubsection{Compatibility of reductions and the exact minimum}
The local criterion settles the question of existence, but reductions in several atoms may be incompatible. The exact minimum takes these prohibitions into account. For this, each local reduction is represented by a vertex, and incompatible combinations of reductions by forbidden sets of vertices.

\begin{definition}[Vertices of reductions]
\label{ltint:p06:vertices}
For each $S\in L_A$, $S\ne A$, we introduce a \emph{vertex} $(A,S)$ of weight $|A|-|S|$. In a set $W$ at most one vertex of each atom is allowed. The group $g(W)$ keeps $S$ in the chosen atom and all ports in the others; the empty set corresponds to $I$. A set is \emph{compatible} if $g(W)$ is working before $C$ is applied. A set of vertices that is not a compatible set is called a \emph{nonface}; in particular, a pair of different vertices of one atom is a nonface. A nonface is \emph{minimal} if none of its proper subsets is a nonface.
\end{definition}

\begin{theorem}[Exact solution through forbidden sets]
\label{ltint:p06:g6-27}
\begin{enumerate}
\item The family of compatible sets is hereditary with respect to taking subsets.
\item Let $\mathcal B$ be the family of minimal nonfaces, including the prohibitions of choosing two different vertices of one atom. Then
\begin{equation}\label{p06:exact-min}
 k_*=n-\max_{\substack{W:\ \nexists B\in\mathcal B\\ B\subseteq W}}
       \sum_{(A,S)\in W}(|A|-|S|).
\end{equation}
\item For the minimum among proper groups from $C$, we additionally restrict the maximum by the conditions $g(W)\in C$, $0<|g(W)|<n$. If there are no solutions, the corresponding cost equals $\infty$.
\end{enumerate}
\end{theorem}
\begin{proof}
\textit{Item~1.} The passage from $W$ to $W'\subseteq W$ restores several entire atoms, and therefore preserves workability by Lemma~\ref{ltint:p06:restore}.

\textit{Item~2.} Any working group gives a unique set: it consists of exactly the vertices $(A,g\cap A)$ for $g\cap A\ne A$. The projections of $g(W)$ onto the atoms recover this set, since the atoms are pairwise disjoint. In a finite hereditary family, each incompatible set contains a minimal incompatible subset, and no compatible set contains it. The weight equals the number of removed ports, since the atoms are disjoint. The maximum is attained, and the formula follows from the equality $|g(W)|=n-\sum_{(A,S)\in W}(|A|-|S|)$.

\textit{Item~3.} The restriction $C$ is applied to the resulting group at the end.
\end{proof}

The description of a hereditary family by minimal nonfaces is standard~\cite{p06-ehrenborg2006}. Here heredity is proved for the restoration of entire atoms, and not of separate ports. If all atoms are singletons and there is no restriction $C$, the working property is monotone, and formula~\eqref{p06:exact-min} means that the minimal working group consists of the ports that have no reduction vertices, together with the smallest set of ports intersecting every minimal nonface. The classical duality of minimal conflicts and minimal covers was established by Reiter~\cite[Theorem~4.4, Corollary~4.5]{g10-reiter1987}. For a monotone predicate of circuit faithfulness, the corresponding duality with the smallest cover of blocking sets is given in~\cite[Proposition~7]{p06-hadad2026}. In our general case, heredity is established for entire atoms; inside a non-singleton atom monotonicity may fail. When constructing the prohibitions for $W$, it suffices to use the rows where the recipient coincides with the donor outside the union of the affected atoms: any original recipient can be replaced by such a one by~\eqref{p06:closed} without changing the mixed input. All the $\Delta$ are checked separately. An arbitrary $C$ may violate heredity; in the worst case the number of prohibitions is large. The formula does not assert polynomial complexity.

\subsubsection{Guarantee from natural traces}
The trials require knowing the answer on mixed inputs. Below we indicate the conditions under which this answer follows from natural traces, and the limit of such an inference.

\begin{proposition}[Witness at a complete intermediate boundary]
\label{ltint:p06:g6-28}
Let a proper group $g$ cover $\Delta$ and satisfy the original tolerances. In the actual continuation we choose an intermediate boundary $W$ through which all the variable paths of the experiment under consideration to the required output pass.
\begin{enumerate}
\item If for each row there exists a natural trace with the correct external tuple, the same remaining arguments and the same value of $W$ as under the substitution of $g$, then $g$ passes the trial.
\item It is also sufficient to have an equivalence on $W$ established in advance, preserved by each subsequent operator together with definedness and not distinguished by the required observations.
\end{enumerate}
\end{proposition}
\begin{proof}
By induction from $W$ to the output, equal arguments give equal descendants; in the case of an equivalence its preservation is applied. The answer of the natural trace is known by natural exactness. The witness and the relation are specified before the modified output is checked; otherwise the criterion would repeat the very equality being sought.
\end{proof}

If the preserved donor values cover all the variable paths, the unchanged arguments coincide and the target is the donor's, the natural donor serves as a witness. The absence of bypass paths is established structurally, and not by a zero gradient on natural inputs. For a single role with fixed $b$, it suffices that the natural relation $R_b$ be closed under mixing by $g$, that is,
\[
 R_b=\operatorname{pr}_g R_b\times\operatorname{pr}_{I\setminus g}R_b .
\]
This is the factorization criterion~\cite{p06-fagin1977}; the cover determines the class from the donor projection. For several roles, consistency of the joint target is required.

If only the behavior of the continuation on natural inputs is known, then a conclusion that the trial is passed is possible only when all the mandatory mixed inputs are natural.

\begin{proposition}[Limit of inference from natural data]
\label{ltint:p06:g6-29}
Let the correct answer be given on the natural inputs $R_b$, and on the other admissible inputs let an arbitrary extension of the continuation be allowed. Suppose that in each context $b$ there exists an admissible answer different from all the mandatory targets in it. Then the existence of a working proper group under any extension is equivalent to the existence of a single informationally sufficient admissible proper group all of whose mandatory mixed inputs are natural and have correct targets. The other preconditions do not depend on the extension.
\end{proposition}
\begin{proof}
Sufficiency follows from natural exactness. For necessity, we choose one extension that returns on each unnatural input an erroneous answer common for the given $b$. Any group that succeeds under it has only natural mandatory inputs; it succeeds under all extensions. It is precisely the existence of such a single answer that allows the order of the quantifiers to be changed.
\end{proof}

For a specific known reader, the requirement of naturalness may be excessive; without a common erroneous answer the stated necessity is not asserted.

\subsection{Sharpness of the bounds on an actual causal transformer}
\label{p06:sharpness}

The local trials determine the existence of a proper group, but not always its minimal size. We construct a family of readers with identical natural answers and local results but with different joint constraints (Theorem~\ref{ltint:p06:g6-30}), and then realize them by standard operators of the transformer (Theorem~\ref{ltint:p06:g6-31}). At the end of the subsection we indicate what is passed on to the next chapter.

In the construction, each role is written twice, on two separately replaceable ports. The reader accepts a mixed input as correct only if the set of pairs in which the copies differ belongs to a given family. By changing this family, one can obtain any minimal size between the bounds~\eqref{p06:bounds} without changing the local results.

\begin{theorem}[Sharpness of the bounds of the local cost]
\label{ltint:p06:g6-30}
Let $m\ge2$. For each $j=1,\ldots,m$ there are two separately replaceable ports $a_j,b_j$, equal to one sign $t_j$ on the natural rows. All tuples $t\in\{-1,1\}^m$ are attainable. One type has two classes of content
\[
 s(t)=\prod_{j=1}^m t_j.
\]
The role is joint; there is one context, and all ordered pairs of donor and recipient are admissible. We consider the acquisition of the value at the given boundary, without any assertion about the preceding formation of a separate $H$-record.

Let $\mathcal K$ be a hereditary family of subsets of $\{1,\ldots,m\}$ containing the empty set and all singletons. On the mixed sign table we define the actual reader
\begin{align*}
 D(a,b)&=\{j:a_j\ne b_j\},\\
 \sigma(D)&=\begin{cases}1,&D\in\mathcal K,\\-1,&D\notin\mathcal K,\end{cases}\\
 F(a,b)&=\left(\prod_{j=1}^m a_j\right)\sigma(D(a,b)).
\end{align*}
Then the following holds.
\begin{enumerate}
\item On the natural rows $F=s$.
\item The atoms are exactly the pairs $\{a_j,b_j\}$.
\item The working groups contain all the ports $a_j$, and the set of indices of the ports $b_j$ left to the recipient belongs to $\mathcal K$.
\item Consequently,
\begin{equation}\label{p06:sharp-min}
 \ell_A=1,\qquad k_*=2m-\max_{D\in\mathcal K}|D|.
\end{equation}
\item In particular, both bounds~\eqref{p06:bounds} are attained.
\item For each $1\le r<m$ there exist readers indistinguishable in experiments with nonmatching copies in at most $r$ atoms, with minima $m$ and $2m-r$.
\end{enumerate}
\end{theorem}
\begin{proof}
\textit{Item~1.} On the natural rows $a=b$, hence $D=\varnothing\in\mathcal K$ and $F=\prod_j t_j=s$.

\textit{Item~2.} Combinations of entire pairs are attainable; replacing just one copy between different natural signs violates their equality. This establishes the atoms.

\textit{Item~3.} If $a_j$ is not preserved, we choose a donor and a recipient differing only in the sign $t_j$. The set of mismatches is empty or equals $\{j\}$, so $\sigma=1$, while the product of the first copies has the wrong sign. If all $a_j$ are preserved, let $U$ be the indices of the second copies left to the recipient. All $D\subseteq U$ are possible: for each such $D$ we change exactly the corresponding signs of the recipient. Therefore the correctness of all the answers is equivalent to $U\in\mathcal K$. The informational part requires at least one copy of each pair, since there are distinguishing natural rows with a change of only this sign. All the first copies are sufficient to recover all the signs and give a cover. Any different classes are separated at a common recipient.

\textit{Item~4.} By Item~3, a working group consists of all $m$ ports $a_j$ and the ports $b_j$ with $j\notin U$, where $U\in\mathcal K$, so its size equals $2m-|U|$. In the atom $\{a_j,b_j\}$ the local solution is $\{a_j\}$, since $\{j\}\in\mathcal K$, and the empty set does not give a cover; hence $\ell_A=1$.

\textit{Item~5.} For $\mathcal K$ consisting of all subsets we obtain $k_*=m$; for only the empty set and the singletons, $k_*=2m-1$. Both values coincide with the corresponding bounds~\eqref{p06:bounds}.

\textit{Item~6.} The families of all subsets and of subsets of size at most $r$ give the same $\sigma$ on $|D|\le r$, but different minima.
\end{proof}

\begin{example}
For $m=2$ and $\mathcal K=\{\varnothing,\{1\},\{2\}\}$ one can leave to the recipient either $b_1$ or $b_2$ separately, transmitting both first copies $a_1,a_2$. The joint reduction violates correctness on a pair in which both signs of the recipient differ from the signs of the donor. The general criterion first establishes the admissible reductions on the closed part of the profile. The cover problem describes the prohibitions already established.
\end{example}

Thus identical trials inside one atom may give different joint minima (already $2$ and $3$ for $m=2$). Pairwise trials may fail to detect a prohibition on a triple. A pairwise or elementwise measurement of effects does not determine interactions of all orders; a decomposition of the effect into interactions for a fixed pair of inputs is given by Vaidyanathan et al.~\cite[Theorem~4.1]{p03b-vaidyanathan2026}. Here what is determined is not the magnitude of such an effect, but the admissibility of groups on all the given rows and their minimal size. A close restriction on single substitutions for a previously chosen class of polynomial hypotheses is studied by Kadu, Kalyanasundaram and Krishnan~\cite{p03b-kadu2026}, Sections~2--3: distinguishability is determined by the attainable states of the interventions; Theorem 2 characterizes the vanishing ideal on two continuous branches. Here the domain is finite, the substitution is performed at one complete boundary, and the statement establishes the exact minimum over arbitrary hereditary families of admissible omissions. Two copies of a role do not form two semantic units.

For the constructive realization we use the positional and aggregation apparatus of Definitions~\ref{ltint:p00:f03}, \ref{ltint:p00:f04} and~\ref{ltint:p00:f05}. Unlike general finite interpolation (Theorem~\ref{ltint:p00:f16}), here it is necessary to realize precisely the declared mixed compatibilities on the physical ports of separate heads.

\begin{theorem}[Realization of prescribed compatibilities by a causal block]
\label{ltint:p06:g6-31}
For each fixed $m$ and each family $\mathcal K$ of Theorem~\ref{ltint:p06:g6-30}, there exists a causal transformer with one block, $2m$ one-dimensional heads, a hidden state of width $2m$, identity normalizations and a finite ReLU-FFN, realizing the indicated natural and mixed sign table on the outputs of separate heads.
\end{theorem}
\begin{proof}
For each role, two heads write the same value on different physical ports. The fully connected transformation realizes the table on all sign tuples, including the tuples attained by substitutions. The details of the construction are given in Appendix~\ref{p06:joint-realization-proof}.
\end{proof}

Finite ReLU interpolation is known~\cite{p06-zhang2017,p06-kajitsuka2024}. Here, in addition, independent physical addresses, actual heads, the complete boundary and a single reader of all substitutions are explicitly specified. The width of the hidden layer of the FFN in the construction equals $2^{2m}$; this is a sufficient size, and not a claim of its minimality. The choice of $\mathcal K$ changes only the continuation. We do not assert that the weights are reached by training, typicality, a cost minimum, a fixed width as $m$ grows, or transfer to other normalizations.

\begin{remark}[Physical calibration as a stronger special contract]
On a declared finite cover, let there be for each joint label at most $k$ natural contexts with weights not below $w_{\min}>0$. For the expected risk on the sample $L_Z$, the discrepancy of the complete probabilistic signature is at most $B_0\sqrt{L_Z}$, $B_0=\sqrt{2k/w_{\min}}$.

For an actual common reader $F_i(a,r)$, suppose that on the allowed comparisons there is an inverse separation $\gamma_i>0$ with respect to the formed group $a$ for a fixed residual, upper sensitivities $L_i^a,L_i^r$, and that the remainders differ by at most $\delta_i$. Then for one class and for distinct classes, respectively,
\begin{align}
 \|a_x-a_{x'}\|&\leq(2B_0\sqrt{L_Z}+L_i^r\delta_i)/\gamma_i,\\
 \|a_x-a_{x'}\|&\geq(\Delta_i-2B_0\sqrt{L_Z}-L_i^r\delta_i)/L_i^a ,
 \label{p06:rr-S}
\end{align}
where
\begin{itemize}
\item $a_x,a_{x'}$ are the formed groups on the two inputs being compared;
\item $\Delta_i>0$ is an independent gap of the signature.
\end{itemize}

The inverse separation can be proved if on the admissible segment the differential differs by $\epsilon<\sigma$ from one linear map with lower bound $\sigma$; then $\gamma_i=\sigma-\epsilon$. A lower singular estimate at each point alone is not sufficient. If the actual admissible donor blocks are closed by Theorem~\ref{p06:alg-F1}, the invariance of natural physical representations extends to actual mixed histories. On a fixed catalog, the old physical defect is bounded by $C_1 L_Z+C_2\sum_i\delta_i^2$, given established positive separation constants, actual formation, transport, definedness and correct failures. In this way the old route to an exact physical homomorphism is preserved. The general functional route does not require this physical invariance, but retains the causal conditions.
\end{remark}

\paragraph{What is passed on to the next chapter.}
For each essential operand and constructor, we check all the mandatory rows of the profile, its actual origin and the preservation of the other data. On naturally covered rows,~\eqref{p06:alg-C6} applies; on contrast-covered rows, the bounds of Chapter~\ref{c4:chapter}; under an established joint price contract,~\eqref{c5:alg-I11-eq}. If the sum of the errors of two rows is smaller than their independent gap, Proposition~\ref{p06:alg-A8} gives a causal contrast without requiring the elimination of copies. For a positive minimal weight and gap, a sufficient bound on the complete functional defect singles out the correct discrete classes, and when the defect vanishes, the joint laws are approximated. An actual lift from each representative and the absence of mandatory failures are necessary separately. No certificate follows from a positive saving in execution alone. The old invariant physical localization and its exact count are preserved in the former domain.

\subsection{Count of semantic units at the complete live boundary}
\label{p06:count}

We pass from the size of one group to the number of distinct external semantic units. Here the unit of counting coincides neither with a coordinate, nor with the number of sites, nor with the number of groups that passed. Definition~\ref{ltint:p06:natural-list} specifies the natural list of pairs at the boundary, and Definition~\ref{ltint:p06:confirmed} the confirmed pairs and their cost. Proposition~\ref{ltint:p06:g6-32} gives the accounting formula and the completeness criterion, Lemma~\ref{ltint:p06:g6-33} monotonicity under refinement of profiles, and Propositions~\ref{ltint:p06:g6-34} and~\ref{ltint:p06:g6-35} the bounds under incomplete information and stability. Subsubsection~\ref{ltint:p06:g6-36} describes the transition to Chapter~\ref{sec:ltint-homomorphism}.

The natural list collects all pairs of a type and a class of content that the language assigns to the natural sites of the boundary on the chosen traces. It is specified before the trials and serves as an upper bound of the count.

\begin{definition}[Natural list]
\label{ltint:p06:natural-list}
For each natural site $i$ on $\zeta$, a domain $D_i$ and a label
\[
 \lambda_i(y)=(q_i,[s_i(y)]),\qquad y\in D_i.
\]
are specified independently of the trials. The natural correspondence is established by Proposition~\ref{ltint:p06:g6-11}; for a previously formed record, its history is checked separately. For a sample $E\subseteq D$ we define the \emph{natural list} $S_\zeta(E)$ as the union of all distinct $\lambda_i(y)$ for $y\in E\cap D_i$. Denote by $S_{\rm var}(E)$ the same union over the \emph{variable} sites, that is, over the sites having at least two classes on the whole of $D_i$.
\end{definition}

A single trace does not turn a variable site into a constant one.

\begin{example}
Let there be two natural sites of one type $q$ at the boundary: site~1 has two classes of content on the whole of $D_1$, and site~2 has one class on the whole of $D_2$. Then for a sample $E$, the pair of site~2 belongs to $S_\zeta(E)$ but does not belong to $S_{\rm var}(E)$ unless it is given by site~1. A site with one class does not distinguish semantic units.
\end{example}

A pair is considered confirmed if, at least at one site and in one profile, a proper group has been found that passes the trial with a donor from the sample. The cost of the pair is the least size of such a group.

\begin{definition}[Confirmed pairs and cost]
\label{ltint:p06:confirmed}
Let $\mathcal P$ be a previously specified family of profiles. In $N_\zeta(E;\mathcal P)$ every distinct external pair is counted that has at least one site, profile and donor $y\in E$ with an admissible proper passing group. When the size of the group is restricted by a number $k$, we obtain $N_\zeta(k,E;\mathcal P)$. The full control is not counted. The alternatives of an ambiguous manifestation are taken jointly; a separate alternative requires its own use. Duplicates between sites and groups are eliminated by union.

For a profile $p$ of a site $i$, let $D_{ip}$ be the domain of donors, let $\kappa_{ip}$ be the minimal size of an admissible proper group, and, in the absence of such a group, $\kappa_{ip}=\infty$. Failure to meet the preconditions excludes a witness; unchecked conditions leave it unknown. By Theorems~\ref{ltint:p06:g6-22} and~\ref{ltint:p06:g6-27}, the cost is determined without changing the group tolerances. For an external pair $\lambda$ we put
\[
 d_E(\lambda;\mathcal P)=
 \min\{\kappa_{ip}:\exists y\in E\cap D_{ip},\
                       \lambda_i(y)=\lambda\},\qquad
 \min\varnothing=\infty.
\]
\end{definition}

The count depends on the design of the trials. Comparison of models requires a common contract of profiles. The number of pairs differs from the cardinality of a set of compatible examples~\cite{p06-li2026} and from measures of distributed use of dimensionality~\cite{p06-elhage2022}. The selection of $E$ is performed after the check on the complete declared domain.

\begin{proposition}[Accounting formula and completeness criterion]
\label{ltint:p06:g6-32}
Consider a finite complete catalog with verified preconditions and a fixed $\mathcal P$. Let $k\ge0$ be an integer budget.
\begin{enumerate}
\item The equalities
\begin{align}
 N_\zeta(k,E;\mathcal P)
  &=\sum_{\lambda\in S_{\rm var}(E)}
       \mathbf1_{\{d_E(\lambda;\mathcal P)\le k\}},\label{p06:count-budget}\\
 N_\zeta(E;\mathcal P)
  &=\sum_{\lambda\in S_{\rm var}(E)}
       \mathbf1_{\{d_E(\lambda;\mathcal P)<\infty\}}.\label{p06:count-all}
\end{align}
hold.
\item The equality $N_\zeta(E;\mathcal P)=|S_{\rm var}(E)|$ for all $E$ is equivalent to the following condition: for each trace $y$ and each pair from $S_{\rm var}(\{y\})$ there exists at least one site with this pair and a profile with the donor $y$ admitting a proper working group under the complete contract.
\item For a complete catalog in the regime of Theorem~\ref{ltint:p06:g6-24}, checking one reducible atom suffices for this condition; in the general case the solvability of~\eqref{p06:hit}--\eqref{p06:proper} is used.
\item For a budget $k$, the same conditions apply with the restriction $|g|\le k$, or formula~\eqref{p06:exact-min}.
\end{enumerate}
\end{proposition}
\begin{proof}
\textit{Item~1.} Each witness gives an external pair from $S_{\rm var}(E)$: the actual column coincides with the independent signature, and a common separating recipient excludes success without distinguishability of classes. Conversely, for finite cost the minimum is attained; the corresponding group, donor and site give the required pair. The indicator is counted once regardless of the number of witnesses.

\textit{Item~2.} The necessity of the completeness condition follows by choosing $E=\{y\}$. For sufficiency, we choose any trace in $E$ generating the given pair and apply the condition for it. The check on the whole profile has already been carried out, and $E$ only selects donors.

\textit{Items~3 and~4} follow from Theorems~\ref{ltint:p06:g6-22}, \ref{ltint:p06:g6-24} and~\ref{ltint:p06:g6-27}.
\end{proof}

The quantity $|S_{\rm var}(E)|$ gives the number of linguistic pairs at variable sites, while $N_\zeta(k,E;\mathcal P)$ counts only the pairs with a confirmed carrier within the budget. A separate count of physical realizations would preserve the distinction between sites and groups of ports that transmit one and the same pair. It is precisely these distinctions that are eliminated in the computation of $N_\zeta(k,E;\mathcal P)$.

The formulas are an accounting after the localization problems have been solved, and not a proof of unconditional completeness. In the regime of the local criterion, it suffices that on each required trace, at least at one site and in one profile, there be an atom $A$ with $S\subsetneq A$ covering all $d\subseteq A$ from $\Delta$, and that for the restricted rows the natural witness condition of Proposition~\ref{ltint:p06:g6-28} hold. Joint reductions then need not be checked. For $n=1$ there are no proper nonempty groups; an unchangeable source does not itself distinguish two classes. The natural list is retained separately in this case.

The count depends on how the profiles are divided into parts. If a profile is replaced by several narrower profiles while all the donors are retained, then the costs do not increase and the count does not decrease.

\begin{lemma}[Monotonicity under refinement of profiles]
\label{ltint:p06:g6-33}
Let an original admissible profile $p$ be replaced by previously specified profiles $p'$ with the same physical labeling, external classes, targets on the retained rows and other preconditions. Rows and mandatory informational pairs are only removed, and $C$ is not tightened. Each new profile satisfies the preconditions, and the union of the donors of the new parts contains all the original donors. Then $\kappa_{ip'}\le\kappa_{ip}$ and, under such a replacement of $\mathcal P$ by $\mathcal P'$,
\begin{align*}
 d_E(\lambda;\mathcal P')&\le d_E(\lambda;\mathcal P),\\
 N_\zeta(k,E;\mathcal P')&\ge N_\zeta(k,E;\mathcal P),\\
 N_\zeta(E;\mathcal P')&\ge N_\zeta(E;\mathcal P).
\end{align*}
\end{lemma}
\begin{proof}
Each passing group retains its size, properness and all the remaining conditions. For each original donor there is a new part containing it, and the same witness. If there were no original witnesses, the original cost is infinite. Comparison of the minima and the accounting formulas give the result.
\end{proof}

An arbitrary change of roles, targets, mandatory comparisons or a loss of donors does not fall under the lemma.

\begin{remark}[Strict dependence on the trial design]
In Theorem~\ref{ltint:p06:g6-30} we take $m=2$, $\mathcal K=\{\varnothing,\{1\},\{2\}\}$. The full table has 16 rows and minimum 3. We narrow it to 12 rows where the sign tuples of the donor and the recipient differ in at most one place, including the diagonal rows. All four donors are retained; for each common recipient, the diagonal donor and the one-step donor distinguish the classes. The group $\{a_1,a_2\}$ is informationally sufficient and passes all rows, since the set of nonmatching copies has size at most one. One port is insufficient: for each $j$ there is a distinguishing pair with a change only in the corresponding atom. The new minimum equals 2.

For $k=2$, on a single trace the number of confirmed pairs changes from 0 to 1, and on the whole domain from 0 to 2. If both profiles are included, the minimum over both is taken. Fixing the design before the trials does not eliminate its influence. The maximal table may become a separate standard for compatible targets and tolerances; its existence for each site is not assumed.
\end{remark}

\begin{remark}[Informational and functional failure]
\label{ltint:p06:failure-kinds}
For independent signs $Z=(u,v)$ and content $s=uv$, no proper port covers all the necessary distinctions. On the natural diagonal $00,11$, for the reader $a\lor b$ each port determines the class, but the substitution of one port from the donor $00$ to the recipient $11$ gives 1 instead of 0. For the reader $a$ on the same natural domain, the group $\{a\}$ passes. Consequently, exact natural decoding does not certify localization.
\end{remark}

When some rows have not been checked, the exact count is unknown, but it can be enclosed between the number of pairs confirmed by proved groups and the number of pairs that have not yet been excluded.

\begin{proposition}[Incomplete information]
\label{ltint:p06:g6-34}
On an exhaustive finite list of pairs and candidates, let $N^-$ be the number of distinct pairs of proved groups, and $N^+$ the number of pairs of all groups not excluded. Then
\[
 N^-\le N_\zeta(E;\mathcal P)\le N^+\le |S_{\rm var}(E)|.
\]
The same inequalities hold under a budget $k$.
\end{proposition}
\begin{proof}
The set of confirmed pairs is contained in the true one, and the true one in the set of still possible pairs, which is contained in the natural list.
\end{proof}

An error on a mandatory admissible row or an uncovered informational distinction excludes a group. An unknown row and a failure of a sufficient criterion do not exclude. For an incomplete catalog, the lower estimate and the outer upper bound are retained; the inner upper estimate refers only to the catalog considered.

\begin{proposition}[Stability and transfer of the experiment]
\label{ltint:p06:g6-35}
\begin{enumerate}
\item If the minimal distance between distinct finite signatures equals $\delta>0$, then a deviation from the reference smaller than $\delta/2$ ensures a unique nearest class. For separate errors of the natural answer and of the transport, their estimates add in the common norm.
\item Bijections of values inside physical blocks and permutations of blocks that simultaneously transport the reader, the domains, the metrics, the marking and the targets preserve the trials, the atomic decomposition, the sizes, the costs $d_E$ and the counting formulas.
\end{enumerate}
\end{proposition}
\begin{proof}
\textit{Item~1} follows from the triangle inequality: the distance to any other class is at least $\delta$ minus the error.

\textit{Item~2} follows from the commutation of blockwise bijections with mixing under the corresponding permutation of the group. All the conditions~\eqref{p06:trial} and~\eqref{p06:closed} are transported, and the cardinality of the group is preserved.
\end{proof}

The first item concerns the recognition of a class, and not the exact law. Mixing distinct physical ports without transfer of the experiment may change the cost.

\subsubsection{Transition to Chapter~\ref{sec:ltint-homomorphism}}
\label{ltint:p06:g6-36}
Chapter~\ref{sec:ltint-homomorphism} on the homomorphism uses the results of this chapter as follows. The first map of Definition~\ref{p01:d16} assigns to a parse the semantic pair $(q,[d_q(c)])$. The second, behavioral correspondence is established by Proposition~\ref{ltint:p06:g6-11}. For the internal homomorphism of Chapter~\ref{sec:ltint-homomorphism} on actually formed records, Corollary~\ref{ltint:p06:g6-19} gives a map into the traced record at a concrete boundary under its own conditions. Definition~\ref{ltint:p06:g6-20} separately specifies the trials of the output and of the transport. Behavioral equality does not prove their success; the count does not choose a single encoding for all operations.

For the whole signature, it remains to check the inputs and outputs of each constructor, the typing, the compatibility of encodings under actual transmission and the closure of admissible histories. Records $s$ and $-s$ at different sites can be made consistent only under actual transmission with correct reading; the existence of a numerical bijection is insufficient. For sequential composition, the admissibility of each subsequent intervention on the attained mixed states is checked. If the exactness of the substitution is derived from the minimum of costs, the conditions of Theorem~\ref{c5:t167} and Corollary~\ref{p07:t06b} are retained. The refinement by the continuation law~\eqref{p06:conditional} is transferred without repeating the proof.

The number of distinct tuples of signatures on a common domain does not exceed the number of distinct complete states at the boundary.

\begin{corollary}[Bound on the number of attainable states]
\label{ltint:p06:state-bound}
On a common domain $D'$, with the same remaining inputs,
\[
 \big|\{(P_i(y))_i:y\in D'\}\big|
 \le |Z_\zeta(D')|.
\]
Here $Z_\zeta(D')$ is the set of complete states at the boundary $\zeta$ for inputs from $D'$.
\end{corollary}
\begin{proof}
The tuple $(P_i(y))_i$ factors through the complete state $Z_\zeta$ by Proposition~\ref{ltint:p06:g6-02}.
\end{proof}

The left-hand side can be replaced by a product of separate cardinalities only when all combinations are attainable. This is a surjection onto the attained tuples, and not an estimate of the number of parameters. In Theorem~\ref{p03b:b7-factor} on extraction on the whole domain, with consistent labels and complete observation with separate domains of answers, the number of components equals the number of distinguishable labels. In Example~\ref{p03b:b7-example}, for $1/8\le\eta<1/4$ one component and two messages of an error-free code remain. These quantities refer to the answers, whereas formulas~\eqref{p06:count-budget}--\eqref{p06:count-all} additionally require actual transmission.

\section{Homomorphism of Linguistic and Internal Semantic Structures}
\label{sec:ltint-homomorphism}

We continue the argument begun in the previous chapter. Let the conclusion
obtained there serve as one of the premises of a new inference. We could
verify each of the two steps separately, presenting the transformer with
all the necessary premises. But then we would disregard
precisely what connects the two steps. Does the first step form
an internal representation of the conclusion, and does the transformer use it
at the second?

In the second chapter we established that to each rule for constructing
a complex expression from simpler ones there corresponds an operation
that determines the meaning of the whole from the meanings of the parts. This defines the
algebra of semantic units. The first of the two homomorphisms that we study maps
linguistic expressions into it, and the transformer carries it out by forming
semantic units while processing the text. Under what conditions does the
second homomorphism arise, the one that connects the semantic units
with the invariants of the internal representations of the transformer?

In our example we can derive the conclusion from the premises and determine
how it is represented in the network. Will the transformer itself obtain a representation
of the same conclusion by operating on the internal representations of the premises?

Suppose that for each of the operations under consideration it has been established that the network
actually reads its arguments, forms the representation of the result
prescribed by the rules of the language, and passes it on to the next operation,
preserving the other necessary data. The theorem on the internal
homomorphism shows that the correspondence is then preserved
along the entire sequence of computations.

The same content may be represented differently at different steps of the
computation. Transforming it sometimes requires
the joint action of several functional ensembles. We establish
under what conditions the algebra of actions on the ensembles of semantic patterns
is isomorphic to the algebra of joint actions of the functional ensembles of the
transformer on the corresponding classes of states. One of these conditions is~---
full coverage of the generating operations and their compositions.

How accurately does the transformer reproduce this algebraic
structure? After a finite number of training steps the correspondence may
be approximate. However, if the error is sufficiently small compared with
the distance between the discrete semantic classes, then the composition of
operations on these classes can be preserved exactly, even though the network still makes errors
in estimating the probabilities of individual interpretations.

The homomorphism defect does not enter the training objective. Why then
can it decrease when we train the transformer to predict
the next token?

Here we again turn to the economics of learning. When the same
value is required in many computations, its reuse
can yield a substantial saving of resources. This saving by itself
does not yet determine which method of computation the transformer will acquire.
What also matters is which weight changes each of the two methods will require.
In one case the network has to learn to use a ready-made
result in a new situation; in the other,~--- to recompute it
from the original data.

We establish under what conditions gradient descent, while reducing
the prediction error, also contributes to reducing the homomorphism defect.
Under these conditions, for each of the sequences of operations under consideration
in which reuse retains a stable
economic advantage, the homomorphism defect tends to zero.
At individual training steps it may also increase.

Studying the \emph{accommodative homomorphism}, we will see that the
correspondence between the semantic operations of the language and the computations of the
transformer can become asymptotically exact, even though both the
internal representations of the semantic units and the ways in which they are
transformed continue to change.

Let us return to the two steps of our argument. With separate verification
we would have presented the transformer with the conclusion of the first inference among the
premises of the second. When the conditions of the theorem on the internal
homomorphism hold, this connection can be traced in the computation itself.
The transformer obtains the conclusion and then uses its internal
representation as an argument of the next operation.

In the second chapter we constructed the algebra of semantic operations, proceeding
solely from the properties of the language. Now we arrive at the same
algebra again, studying the internal structure of a trained transformer.
This time its operations are performed by the network itself.

This chapter proves both homomorphisms discussed above. The paper considers three objects. The first object is the language, that is, the expressions, their parses, and the semantic algebra of Chapter~\ref{sec:p01}. The second object consists of the semantic units that are formed and reused inside the transformer (Chapter~\ref{c5:chapter}). The third object is the invariant structures of the internal representations of the transformer (Chapters~\ref{p03a:chapter}, \ref{p03b:chapter}, and~\ref{sec:ltint-semantic-invariants}). The first homomorphism maps the language to semantic units and is realized by the transformer. The second homomorphism maps semantic units to invariant structures.

The chapter is organized as follows. Section~\ref{p07:language} defines the first map as the language determines it, and proves that it preserves the syntactic operations, including those on joint masses of ambiguous objects. Section~\ref{p07:behavior} establishes that a trained network with zero excess risk on a diagnostic domain reproduces the semantic classes and the operations on them in its observable responses, and that for a sufficiently small risk it preserves the distinguishability of the classes. Section~\ref{p07:internal} constructs the second map from the representations of semantic units at sites and proves the internal homomorphism (Theorem~\ref{ltint:p07:g2-06}) and the correspondence of the algebras of joint functional actions (Theorem~\ref{p07:alg-A10}). Section~\ref{p07:existence} shows that the conditions of the internal homomorphism can be satisfied simultaneously for the whole finite signature in one finite profile. Section~\ref{p07:generation} transfers the established correspondences to text generation.

The remaining sections consider approximate correspondence. Section~\ref{p07:structural-score} introduces the homomorphism defect and the functional defect. Section~\ref{p07:acquisition-price} distinguishes the cost of execution from the cost of acquisition. Sections~\ref{p07:trajectory}--\ref{p07:directed-growth} estimate the defect and its change under gradient training. Section~\ref{p07:execution-boundary} shows that a saving at execution does not by itself determine the training trajectory. Section~\ref{p07:asymptotic} defines the accommodation homomorphism, and Section~\ref{p07:main-accommodation} contains the main theorem about it.

Compositionality as preservation of operations under the interpretation of a language is a well-known principle: in the algebraic formulation, the assignment of meanings is required to be a homomorphism of the syntactic algebra~\cite[Sec.~1]{kracht2006}. In particular, in~\cite{p07-an2026} it is studied through the error of an auxiliary trainable operator over representations, and in~\cite[Definitions~2.4, 3.1, 4.1]{p03b-gauderis2026} --- through consistent maps between syntactic and semantic structures of a computational model. Maeda et al.~\cite[Secs.~1.2--1.3, 7.1--7.3]{g10-maeda2026} formulate compositionality through a homomorphism and treat representation learning as an inverse problem of factorizing this map. Below, the second map is established from verified physical representations, and not merely from the existence of a factorization. The general apparatus of causal abstraction and of consistency of interventions is considered in~\cite{p03b-geiger2025}, \cite[Definitions~28, 46, Propositions~29, 47]{p03b-lorenz2026}. Here the task is to establish a correspondence with an independently specified semantic algebra on the basis of the actual operations of the model, including the formation, reading, and transfer of representations. The mere possibility of decoding the value is insufficient for such an inference. As shown by Sutter et al.~\cite[Definition~7, Theorem~1]{p03-sutter2025}, when their assumptions~1--5 hold and the nonlinear alignment map may be chosen freely, any algorithm for a task turns out to be a distributed abstraction of a network that solves it. The admissible interventions in this theorem are restricted to substitutions of values attainable on the inputs of the task, including sequential substitutions.

\subsection{From a Linguistic Expression to the Semantic Algebra}
\label{p07:language}

First we define the first of the two maps as the language determines it. We use the types and the contextual congruence of Chapter~\ref{sec:p01}. The work of the transformer is compared with this map: Section~\ref{p07:behavior} establishes that the trained network reproduces the semantic classes and the operations on them in its responses, and Chapter~\ref{c5:chapter} describes the formation of semantic units inside the network. This subsection introduces the semantic classes and the quotient operations (Definition~\ref{ltint:p07:classes}), proves that the first map preserves the syntactic operations (Proposition~\ref{ltint:p07:g2-01}), and then transfers this preservation to the joint masses of ambiguous objects (Definition~\ref{ltint:p07:joint-state} and Proposition~\ref{ltint:p07:g2-02}).

The language assigns a content to each admissible parse of an expression. Two contents that no context distinguishes carry the same meaning, and the class of such contents is called a semantic class. A syntactic operation builds the expression of a whole from the expressions of its parts, and the corresponding quotient operation builds the semantic class of the whole from the semantic classes of its parts.

\begin{definition}[Semantic classes and quotient operations]
\label{ltint:p07:classes}
For each type~$q$ the following are considered:
\begin{itemize}
\item $X_q$ --- the set of admissible \emph{parses} of expressions of type $q$, that is, the syntactic configurations of Definition~\ref{p01:d07};
\item $C_q$ --- the set of contents of this type;
\item $d_q:X_q\to C_q$ --- the \emph{content map}, which assigns to a parse its content, subject to the \emph{compositional contract} of Definition~\ref{p01:d07}: the content of the result of a syntactic constructor equals the result of the semantic constructor on the contents of the operands;
\item $\approx_q$ --- the \emph{strong contextual congruence}, that is, the contextual equivalence of Definition~\ref{p01:d08}, which by Theorem~\ref{p01:t06} preserves definiteness and the results of operations;
\item $L_q=C_q/{\approx_q}$ --- the set of \emph{semantic classes} of type~$q$, that is, the quotient structure of Definition~\ref{p01:d16}; a pair consisting of a type and a semantic class is a semantic unit;
\item $f_X$ and $\bar f$ --- the corresponding syntactic and quotient semantic operations; $\bar f$ is induced on semantic classes by Theorem~\ref{p01:t06}.
\end{itemize}
The type accounts for the necessary shared roles, the world, the horizon, and the remaining semantic depth (Definition~\ref{p01:d14} and Proposition~\ref{p01:t22}).
\end{definition}

When the content is not fully determined, the joint distribution is considered. The class is chosen relative to the declared system of observations, and not by an independent choice of alternatives for its parts.

\begin{example}
Let the expressions of one type be notations for sums of natural numbers, let the content of an expression be its value, let the only syntactic operation join two expressions with the sign ``$+$'', and let the observation report the parity of the value. A context adds a fixed number to the value, so two values are contextually equivalent if and only if they have the same parity. The set of semantic classes consists of two classes, the even and the odd, and the quotient operation is addition modulo~2. The expressions ``$2+3$'' and ``$1$'' lie in the class of odd values, and the class of the expression ``$(2+3)+1$'' equals the sum of two odd classes, that is, the even class.
\end{example}

The first map assigns to a parse the semantic class of its content. The following proposition states that this map carries syntactic composition to the quotient operation.

\begin{proposition}[The first map]
\label{ltint:p07:g2-01}
The map
\[
 \bar d_q(x)=[d_q(x)]
\]
preserves every admissible syntactic composition:
\begin{equation}\label{p07:denotation}
 \bar d_q(f_X(x_1,\ldots,x_k))
 =\bar f(\bar d_{q_1}(x_1),\ldots,\bar d_{q_k}(x_k)).
\end{equation}
Here
\begin{itemize}
\item $q_1,\ldots,q_k$ are the types of the operands;
\item $q$ is the type of the result.
\end{itemize}
For bounded semantic depth, the corresponding transfer of k-equivalence is applied (Proposition~\ref{p01:t22}).
\end{proposition}
\begin{proof}
The compositional contract gives equality of contents already before passing to the semantic classes. The correctness of the quotient operation follows from Theorem~\ref{p01:t06}; for a bounded horizon, Proposition~\ref{p01:t22} is applied. Passing to classes gives~\eqref{p07:denotation}. The contract for a specific grammar is ensured by the results of Chapter~\ref{sec:p01}, in particular by Theorem~\ref{p01:t13}.
\end{proof}
The converse preservation of the definiteness of syntax is not asserted.

An ambiguous object carries several alternatives with masses. If two roles are linked, for example if they refer to the same referent, then the result of an operation depends on the joint mass of the alternatives, and not only on the individual distributions of the roles. Therefore, for ambiguous objects it is necessary to preserve the joint mass, and not only the individual distributions of the operands, and the operations are defined on joint states of the roles.

\begin{definition}[Joint states of roles]
\label{ltint:p07:joint-state}
Let, as in Definition~\ref{p01:d21}, each role have a finite carrier, and let a typed undefined value~$\bot$ be included in the carrier of each role. Let the steps of the declared history (Definition~\ref{p01:d06}) be numbered by an index~$i$. The following are considered:
\begin{itemize}
\item $X_i$ --- the set of joint states of the roles needed in the remainder of the declared history;
\item $G_i:X_i\to X_{i+1}$ --- the operation of step~$i$: it performs the strict totalization of the constructor (Definition~\ref{p01:d08}), adds the result, keeps all roles that are still needed, and removes only those that have been used for the last time.
\end{itemize}
The world and compatibility are included in the state or fixed in the contract.
\end{definition}

The operation of a step acts linearly on the joint mass of states: the mass of each state is transferred to its image. The matrix of this transfer is a deterministic kernel in the sense of Definition~\ref{p01:d23}, built from the map~$G_i$.

\begin{proposition}[Composition of joint semantic operations]
\label{ltint:p07:g2-02}
For a finite signature and a finite declared history, define the matrix $B_i$ and the mass transformation $m_i$:
\begin{align}
 B_i(y,x)&=\mathbf{1}_{\{y=G_i(x)\}},\label{p07:mass-matrix}\\
 m_{i+1}(y)&=\sum_{x\in X_i} B_i(y,x)m_i(x).\label{p07:mass-step}
\end{align}
Here
\begin{itemize}
\item $x\in X_i$ is the joint state of the roles before the step;
\item $y\in X_{i+1}$ is the joint state after the step;
\item $m_i\geq0$ is a joint, not necessarily normalized, mass on $X_i$;
\item $B_{G_\ell\circ\cdots\circ G_1}$ is the matrix built by formula~\eqref{p07:mass-matrix} for the composition of the step operations.
\end{itemize}
Then the following statements hold.
\begin{enumerate}
\item Mass is preserved:
\[
 \sum_y m_{i+1}(y)=\sum_x m_i(x).
\]
\item The step matrices obey the composition law:
\[
 B_\ell\cdots B_1=B_{G_\ell\circ\cdots\circ G_1}.
\]
\item The joint law of the preserved roles and of the result is the image of the initial joint mass.
\item If a role is used several times, all its uses refer to one value in the initial state.
\item For given stochastic kernels, the composition of kernels is applied in the same way.
\end{enumerate}
\end{proposition}
\begin{proof}
Each column of $B_i$ has sum one. Interchanging finite sums proves the preservation of mass (item~1) and the composition law (item~2). For a directed acyclic graph, an admissible topological order is chosen; a shared role remains in the state until its last use, whence items~3 and~4 follow. Item~5 is obtained by the same argument, since the columns of a stochastic kernel also have sum one. The details and an example in which equal marginals give different results are given in Appendix~\ref{p07:joint-proof}.
\end{proof}

\begin{example}
Let two roles with the carrier $\{a,b\}$ refer to the same referent, and let the joint mass equal $1/2$ on the pairs $(a,a)$ and $(b,b)$. Its individual distributions of the roles are the same as those of the product of masses equal to $1/4$ on each of the four pairs. For a constructor that checks the equality of the values of the two roles, the joint mass gives the answer ``yes'' with mass~$1$, and the product of masses gives it with mass~$1/2$.
\end{example}

Conditional observation multiplies the mass by a nonnegative likelihood. Normalization is admissible only for a positive total mass. Zero mass is not the undefined value $\bot$. The law~\eqref{p07:mass-step} describes the transformation of an already formed joint object, and not its extraction from arbitrary text.

\subsection{Correspondence of Observable Responses}
\label{p07:behavior}

Fix one trained causal transformer (Definition~\ref{p04:o5}) with parameters $\theta$ and compare its observable responses with the semantic algebra of the previous section. First, Remark~\ref{ltint:p07:terms} recalls the words that describe the trials of the model, and Definition~\ref{ltint:p07:diag} defines the excess risk on a diagnostic domain. Then Theorem~\ref{ltint:p07:g2-03} establishes the correspondence of observable responses at zero risk, and Corollary~\ref{ltint:p07:g2-04} establishes the distinguishability of classes at a small nonzero risk.

The trials of the model compare its work on texts of the language with its work on states changed by an intervention. The following remark recalls where the names of these two kinds of work and of their parts are defined.

\begin{remark}[Traces, uses, and substitutions]
\label{ltint:p07:terms}
The words that describe the trials of the model are defined in the previous chapters. A trace, a natural trace, and a modified trace are defined in Definition~\ref{ltint:p06:interface}: a trace is a run of the computation on one input, that is, the actual sequence of states of the instance (Definition~\ref{ltint:p00:f01}) while one text is processed. Natural inputs, states, and responses are defined in Definition~\ref{c4:r-realizations}; in this chapter a text is natural if it belongs to the declared family of texts of the language and is processed in the standard way, without interventions. A substitution, a donor, and a mixed input are defined in Definition~\ref{c4:r-substitution}, and the donor, the recipient, and the mixed states under a substitution of the record are defined in Definition~\ref{c5:x2-subst}. In the substitution of Subsection~\ref{p06:formed-record}, the value formed in the run of the donor is written into the ports of the run of the recipient, and the other data of the recipient are preserved; the resulting tuples, traces, and states are mixed (Fig.~\ref{fig:substitution}). A use, a separating use, a row of a constructor, and a defined and an undefined row are defined in Definition~\ref{ltint:p06:use}.
\end{remark}

To compare the responses of the model with the language, the system of separating observations is fixed in advance and independently of the model. Each diagnostic use compares the continuation law prescribed by the language with the law produced by the model. The excess risk sums these discrepancies with the weights of the uses.

\begin{definition}[Excess risk on a diagnostic domain]
\label{ltint:p07:diag}
The system of separating observations and the external domain of definition are specified independently of the transformer. For a natural \emph{diagnostic} use~$d$ the following are considered:
\begin{itemize}
\item $P_d$ --- the external conditional law, that is, the continuation law prescribed by the language;
\item $Q_d$ --- the law of the predictor, that is, the continuation law produced by the model;
\item $\mu(d)>0$ --- the weight of the use.
\end{itemize}
The \emph{excess risk} on the diagnostic domain is the quantity
\begin{equation}\label{p07:risk}
 \Delta=\sum_d\mu(d)\operatorname{KL}(P_d\Vert Q_d).
\end{equation}
\end{definition}

For the full observable continuation or the corresponding chain sum, this is the decomposition of Theorem~\ref{c4:t90}. The observations for the language and for the model must coincide; every verified use enters the declared decomposition. The external signature $P_q(s)$ of a class $s$ contains the data on type, definiteness, and required continuations, as in Definition~\ref{ltint:p06:g6-01}. A \emph{response class} is a class of natural states with identical responses to all declared probes, as in Proposition~\ref{ltint:p06:g6-11}.

Zero excess risk means that on every diagnostic use the model produces the same law as the language. The following theorem derives from this that the response classes of the model are in a one-to-one correspondence with the semantic classes, and that the operations on the response classes repeat the quotient operations of the language.

\begin{theorem}[Correspondence of observable responses]
\label{ltint:p07:g2-03}
Let $\Delta=0$ on the declared diagnostic domain. Let the natural traces cover all declared representatives and results, and let the system of observations be sufficient to distinguish the declared semantic classes.
\begin{enumerate}
\item Between the covered classes and the classes of actual natural responses there is a unique bijection $\varphi_{\mathrm{beh},q}$ that matches the signatures.
\item For each constructor $f$, consider the relation between actual input and output traces, including joint arguments and preserved roles. Its projection onto the response classes defines a single-valued operation $\bar F_{\mathrm{beh},f}$ on the covered domain, and
\begin{equation}\label{p07:behavior-eq}
 \bar F_{\mathrm{beh},f}(\varphi_{\mathrm{beh},q_1}(s_1),
 \ldots,\varphi_{\mathrm{beh},q_k}(s_k))
 =\varphi_{\mathrm{beh},q}(\bar f(s_1,\ldots,s_k)).
\end{equation}
The equality holds on all covered defined rows.
\end{enumerate}
For a strong partial homomorphism on the declared algebra, we additionally require coverage of all its admissible tuples and the correct observable $\bot$ on rows that are type-admissible but semantically undefined.
\end{theorem}
\begin{proof}
\textit{Item~1.} The nonnegativity of each KL term and the positivity of the weight give $P_d=Q_d$ on the diagnostic domain. For finite laws with positive model probabilities this also follows from Pinsker's inequality~\cite{ltint-training-fedotov2003}. Under identical observations the external signatures and the actual responses coincide. On the complete live boundary (Definition~\ref{ltint:p00:boundary}) the reading determines the response, so the information criterion and the behavioral correspondence of Chapter~\ref{sec:ltint-semantic-invariants} (Proposition~\ref{ltint:p06:g6-11}) apply.

\textit{Item~2.} If two actual traces have identical input classes and consistent roles, the strong congruence gives the same result class and the same definiteness. The accuracy of the signatures gives coincidence of the classes of actual output responses. Consequently, the projection of the relation is single-valued. Coverage ensures the existence of the operation on the declared domain; hence~\eqref{p07:behavior-eq}. Induction on the term preserves the composition of classes, but by itself does not ensure the physical realizability of sequential interventions.
\end{proof}

An exact law with zero probabilities may be unattainable for a finite softmax. The theorem is conditional on the exact law, and not on the existence of a finite network realizing every such law. Moreover, the response classes are not the classes of all physical states of the network.

At nonzero risk the law of the model is only close to the law of the language. If the discrepancy is small compared with the distance between the signatures of different classes, then each class is still recognized by the nearest signature.

\begin{corollary}[Distinguishability at nonzero risk]
\label{ltint:p07:g2-04}
Let the diagnostic system be finite, let $\mu(d)\geq\mu_{\min}>0$, and let the distance between signatures be measured by the maximum of the total variation over the declared probes. Let
\[
 \gamma=\min_{q,s\ne s'}\max_c
 \operatorname{TV}(P_s^c,P_{s'}^c)>0.
\]
Here:
\begin{itemize}
\item $\gamma$ is the smallest, over pairs of distinct classes of one type, distance between their signatures;
\item $\operatorname{TV}$ is the total variation;
\item $c$ is the separating context of the declared probe;
\item $P_s^c$ is the external law of the class $s$ in the context $c$;
\item $Q_d^c$ is the law of the predictor in the same context for the use $d$ that presents the class $s$.
\end{itemize}
Let each KL term used enter~\eqref{p07:risk} with the indicated positive weight, or be bounded by the corresponding summand through a common observation. Then the following statements hold.
\begin{enumerate}
\item The deviation of the law of the predictor from the external law is bounded:
\[
 \max_c\operatorname{TV}(P_s^c,Q_d^c)
 \leq \sqrt{\frac{\Delta}{2\mu_{\min}}}.
\]
\item Under
\begin{equation}\label{p07:gap-class}
 \Delta<\frac{\mu_{\min}\gamma^2}{2}
\end{equation}
the nearest class is unique and equal to the target one.
\item Under condition~\eqref{p07:gap-class}, on the covered rows \eqref{p07:behavior-eq} is preserved for the classes of this fixed identification, including the declared definiteness.
\end{enumerate}
\end{corollary}
\begin{proof}
\textit{Item~1.} Each nonnegative summand of the risk does not exceed the sum. Pinsker's inequality gives a squared distance of at most $\Delta/(2\mu_{\min})$.

\textit{Item~2.} From~\eqref{p07:gap-class} we obtain a deviation strictly less than $\gamma/2$. By the triangle inequality and Proposition~\ref{ltint:p06:g6-35}, all other classes are farther away.

\textit{Item~3.} We apply the proof of Theorem~\ref{ltint:p07:g2-03} to the identified classes.
\end{proof}
This is distinguishability of fixed target classes, and not the recovery of an unknown partition. The probabilities may differ; physical computation of this identification is not assumed. Zero weights, $\gamma=0$, and uncovered contexts are not covered.

\subsection{Internal Homomorphism on Sites}
\label{p07:internal}

The result on observable responses does not answer the question of whether the model uses a previously formed operand or recomputes the answer from the source text. For the second map we apply the criteria of formation and traceability of Chapter~\ref{sec:ltint-semantic-invariants}. This subsection introduces the representations of semantic units at sites and the second map (Definition~\ref{ltint:p07:g2-05} and Lemma~\ref{ltint:p07:int-correct}), proves the internal homomorphism (Theorem~\ref{ltint:p07:g2-06}) and the preservation of operations by the composition of the two maps (Corollary~\ref{ltint:p07:two-maps-cor}). Then Lemmas~\ref{ltint:p07:g2-07} and~\ref{ltint:p07:g2-08} give ways to verify the output condition of the theorem, and Theorem~\ref{p07:alg-A10} extends the correspondence to joint functional actions.

A semantic unit inside the network is represented by a value on some group of ports. At different parts of the computation the same unit may be represented differently: in another group of ports, in another dimension, and in another encoding. The second map assigns to a semantic class not one such value, but the class of all its representations at the declared sites.

\begin{definition}[Representations of a semantic unit at sites]
\label{ltint:p07:g2-05}
A site is understood in the sense of Definition~\ref{ltint:p06:interface}: it is a declared group of physical ports on the complete live boundary (Definition~\ref{ltint:p00:boundary}). For each declared site $i$ of type $q$, under the conditions of Corollary~\ref{ltint:p06:g6-19} and Definition~\ref{ltint:p06:g6-21}, the following are fixed:
\begin{itemize}
\item $L_i\subseteq L_q$ --- the covered domain of semantic classes;
\item $J_i:L_i\to V_i$ --- the invariant \emph{representation} in the declared group of physical ports $V_i$, whose origin and actual use have been established; this is a verified record of the class in the sense of Definition~\ref{ltint:p06:g6-20};
\item a sufficient system of actual separating uses and the full state (Definition~\ref{ltint:p00:boundary}) of the remaining live arguments.
\end{itemize}
The set $J_i(L_i)$ is called the \emph{natural image} of the site $i$. On the disjoint union of labeled natural images, the representations $(i,J_i(s))$ and $(j,J_j(t))$ of the same type are identified if and only if $s=t$. Denote by $I_q^{\mathrm{int}}$ the resulting quotient set, and by
\[
 \varphi_{\mathrm{int},q}(s)=[(i,J_i(s))]
\]
the correspondence on the union of the covered domains.
\end{definition}

\begin{lemma}[Correctness of the second map]
\label{ltint:p07:int-correct}
\begin{enumerate}
\item Under the conditions of Corollary~\ref{ltint:p06:g6-19}, the representation $J_i$ is injective on $L_i$.
\item The correspondence $\varphi_{\mathrm{int},q}$ is single-valued and bijective on the covered quotient.
\end{enumerate}
\end{lemma}
\begin{proof}
\textit{Item~1} is Corollary~\ref{ltint:p06:g6-19}. \textit{Item~2.} The injectivity of each representation makes it possible to determine its class, and the identification relation removes the dependence on the choice of site.
\end{proof}

A consistent change of coordinates together with the readers, the marking, and the interventions preserves the correspondence. Each class of the quotient set $I_q^{\mathrm{int}}$ is a class of equivalent representations of one semantic unit. The quotient set itself is an auxiliary mathematical object, and not a physical reader or a component of the computation that transmits values. At each site there is its own domain of represented semantic units and its own local invariant representations of these units. Equivalence in meaning does not presuppose a common physical invariant, identical coordinates, or a universal transformation between sites.

\begin{example}
Let $L_q=\{s,t\}$ and let two sites cover both classes. At the site~$i$ with the space $V_i=\mathbb R$ the representations are $J_i(s)=0$ and $J_i(t)=1$, and at the site~$j$ with the space $V_j=\mathbb R^2$ they are $J_j(s)=(1,0)$ and $J_j(t)=(0,1)$. Then the quotient set $I_q^{\mathrm{int}}$ consists of the two classes $\{(i,0),(j,(1,0))\}$ and $\{(i,1),(j,(0,1))\}$. The representations of one class at the two sites have different dimensions and encodings, but fall into one class of the quotient set.
\end{example}

A computational segment of the network carries the representations of the operands at the input sites to a value at the output site. The internal homomorphism means that this segment performs on classes of representations the same operation that the language performs on semantic classes. A \emph{computational segment} is the part of the computation of an instance from the input groups of ports to the output group, as in Definition~\ref{ltint:p06:g6-20}.

\begin{theorem}[Internal homomorphism on sites]
\label{ltint:p07:g2-06}
For each constructor $f$ of the entire declared signature, let an actual computational segment $F$ be given independently of $\varphi_{\mathrm{int}}$, covering the declared type-admissible natural and mixed tuples. The input groups and the output group $j$ satisfy Definition~\ref{ltint:p07:g2-05}. Assume:
\begin{enumerate}
\item All required operands have already been formed and are actually read. An admissible donor replacement preserves the consistent remaining live arguments; shared roles are substituted jointly.
\item On a defined row, the actual computation and the a priori specified physical reading of the output give $J_j(\bar f(s_1,\ldots,s_k))$; on an undefined row, the prescribed $\bot$ is observed. The trial of Definition~\ref{ltint:p06:g6-20} or the sufficient condition of Lemmas~\ref{ltint:p07:g2-07}--\ref{ltint:p07:g2-08} is applied.
\item For each subsequent operation, the actual transfer gives the required input code $J_{i'}(s)$, preserving the other still needed live data, compatibility, and admissibility. For sequential interventions, the condition is verified on the recursively reached states.
\end{enumerate}
Then the following statements hold.
\begin{enumerate}
\item[(a)] The projection of the actual relation between the input and output groups onto $I_q^{\mathrm{int}}$ is the graph of a unique partial operation $\bar F_{\mathrm{int},f}$ on the covering.
\item[(b)] On all covered defined rows,
\begin{equation}\label{p07:internal-eq}
\begin{split}
 \varphi_{\mathrm{int},q}(\bar f(s_1,\ldots,s_k))
 ={}&\bar F_{\mathrm{int},f}(
 \varphi_{\mathrm{int},q_1}(s_1),\ldots,\\
 &\varphi_{\mathrm{int},q_k}(s_k)).
\end{split}
\end{equation}
\item[(c)] With full coverage of the declared defined and undefined rows, the definiteness also coincides.
\item[(d)] For the declared histories, the composition of actual segments preserves the correspondence with the external term and the joint mass.
\end{enumerate}
\end{theorem}
\begin{proof}
\textit{Statements~(a)--(c).} The actual relation is projected independently of the external operation. For identical quotient inputs and consistent roles, the contextual congruence gives the same result class and the same definiteness. The second condition certifies the corresponding output representations. Therefore the projection is single-valued, and coverage ensures existence on the declared domain. This gives~\eqref{p07:internal-eq}, without assigning the physical $F$ as a transfer of the external operation through a decoder.

\textit{Statement~(d).} For a history, induction on the actual topological order is used. The invariant contains the correct representations of all operands that are still needed and the admissibility of the remaining arguments. The first and third conditions give the actual inputs of the next step, the second gives its correct output, and the third gives preservation of the invariant. A detailed verification of the descent and of the history is given in Appendix~\ref{p07:history-proof}.
\end{proof}

The second homomorphism is established through local correspondences on the input and output sites. The conditions of the theorem ensure the consistency of these correspondences with the actual operations: the input sites may be different, and preservation of meaning under transfer does not require preservation of the way it is represented. Closure of the whole semantic algebra at each individual site is not assumed. The factorization serves to match local representations by meaning.

Now all three objects of the chapter are joined into one chain: the first map carries a parse of an expression to a semantic class, and the second map carries the semantic class to the class of its internal representations.

\begin{corollary}[Composition of the two maps]
\label{ltint:p07:two-maps-cor}
Under the conditions of Proposition~\ref{ltint:p07:g2-01} and Theorem~\ref{ltint:p07:g2-06}, the composition of the two maps
\begin{equation}\label{p07:two-maps}
 X_q\xrightarrow{\bar d_q}L_q
 \xrightarrow{\varphi_{\mathrm{int},q}} I_q^{\mathrm{int}}
\end{equation}
preserves the corresponding operations on the declared covering.
\end{corollary}
\begin{proof}
The first map carries the syntactic composition to the quotient operation by~\eqref{p07:denotation}, and the second carries the quotient operation to the operation $\bar F_{\mathrm{int},f}$ by~\eqref{p07:internal-eq}. Substituting the first equality into the second gives the statement.
\end{proof}

Different physical sites may have different dimensions and encodings. For an essential operand, a compatible substitution that changes the independent target while keeping the remaining arguments fixed changes the distinguishable representation or response by the second condition; this is a causal use. For an inessential operand, no artificial effect is required.

Experimental studies of internal operations show the necessity of distinguishing the availability of a state, the causal use of a representation, and the closure of a family of operations. Chen et al.~\cite[Secs.~3--7]{g10-chen2026assembly} study the connection of verified interfaces, and Yang~\cite[Secs.~3, 5--6]{g10-yang2026} separates these checks for affine actions on a bounded catalog. The success of one trial does not ensure the remaining conditions of the theorem.

There are two ways to certify the output equality of the second condition of Theorem~\ref{ltint:p07:g2-06} without accepting it as an unverified assumption. The first way compares the responses of one and the same reader (Definition~\ref{p03a:d4}) to the actual output and to the representations of all classes.

\begin{lemma}[Controlled response and output representation]
\label{ltint:p07:g2-07}
Let the following be given:
\begin{itemize}
\item $w$ --- an actual output representation;
\item $s_*$ --- a target class from $L_j$;
\item $P(s)=(P_c(s))_c$ --- a sufficient, that is, injective, signature;
\item $A_c$ --- the actual reader of the probe $c$; for each probe it is applied at the same full residual state $r_c$.
\end{itemize}
Assume
\begin{align*}
 A_c(J_j(s);r_c)&=P_c(s) &&\text{for all }s,c,\\
 A_c(w;r_c)&=P_c(s_*) &&\text{for all }c,\\
 w&\in J_j(L_j).
\end{align*}
Then $w=J_j(s_*)$.
\end{lemma}
\begin{proof}
Membership in the image gives $w=J_j(s')$ for some $s'\in L_j$. The first two equalities with one reader and one residual give $P(s')=P(s_*)$. The injectivity of the signature gives $s'=s_*$.
\end{proof}

Both additional conditions of the lemma are essential. If the residuals differ, even a correct response to representations from a natural image is insufficient. If membership in the image has not been verified, the correct sign may be obtained with half of the required representation (Definition~\ref{ltint:p06:g6-20} and the counterexample following it). The next operator is entitled to distinguish these representations.

\begin{example}
Let the reader add the representation to the residual, $A(v,r)=v+r$, let the natural residual be $r=0$, and let the target representation be $1$. The mixed representation $-1$ with the residual $2$ gives the same answer $1$, although it differs from the target one. Therefore a comparison at a reader without a common residual does not certify the representation.
\end{example}

The second way relies on the economic condition of Chapter~\ref{c5:chapter}: at the cost minimum, a substitution of the donor representation reproduces the natural response of the donor.

\begin{lemma}[Economic condition for the output trial]
\label{ltint:p07:g2-08}
Let the conditions of Corollary~\ref{p07:t06b} and Proposition~\ref{ltint:p06:g6-10} hold for the declared group.
\begin{enumerate}
\item If the independent target of the mixed experiment coincides with the natural response of the donor under the same positive contexts and consistent preserved roles, then the actual response coincides with this target. When the remaining conditions of Lemma~\ref{ltint:p07:g2-07} hold, this gives the exact output representation.
\item If, however, the previously declared preserved vector of actual outputs and its resource contract already include the physical representation, and the natural donor with the same residual has the representation $J_j(s_*)$, then the equality of the whole vector directly gives $w=J_j(s_*)$.
\end{enumerate}
\end{lemma}
\begin{proof}
We apply the donor result of Chapter~\ref{c5:chapter} with its conditions of admissible competitors, cost, orthogonal decomposition, and residual estimate. \textit{Item~1.} The donor result gives equality of responses; we apply Lemma~\ref{ltint:p07:g2-07}. \textit{Item~2.} We project the equality of the preserved vector onto the physical representation already included in it.
\end{proof}
It is not permissible, after the experiment, to extend the cost criterion that originally referred only to the response and to regard the former cost minimum condition as preserved. For the extended vector, a separate proven resource contract is necessary. It is not assumed that an arbitrary trained transformer attains the cost minimum.

We now combine the ways of verification. Suppose that on each separating probe the target of the substitution coincides with the natural
response of the donor. Under the conditions of Lemma~\ref{ltint:p07:g2-08}, the computation
reproduces these responses. If the output belongs to the set of natural
representations of the given site, Lemma~\ref{ltint:p07:g2-07} gives equality of the target and the
actual representations when compared at the same reader with identical
remaining arguments. Given a verified transfer, Theorem~\ref{ltint:p07:g2-06}
establishes the single-valuedness of the operation on semantic classes and the preservation of
composition along the declared history. To extend the result to new
histories, it is necessary to establish that their actually reached states belong
to the verified domain.

\paragraph*{The boundary of causal inference.}
Proposition~\ref{c4:t21}, Theorem~\ref{c4:t22}, Corollary~\ref{c4:t23} on identical natural predictions with different participation of internal components, and the counterexample of Chapter~\ref{sec:ltint-semantic-invariants} show why the conditions of the second and third items of Theorem~\ref{ltint:p07:g2-06} do not follow from the negative log-likelihood (NLL) on natural texts. There is also an independent limitation of observability: worlds with $E_r=E^2$ and $E_r=E^3$ may have the same text law if the text does not distinguish the truth of the law. Then even behavioral preservation of the whole external algebra cannot be derived from such training. For the internal theorem, observability and actual certificates of computations are needed simultaneously, that is, the verified conditions of the second and third items. An experimental example of the dependence of intermediate representations on a shared argument of several paths is considered by Chang et al.~\cite[Sec.~7, App.~H.4]{p07-chang2026}; this is an example of the importance of controlling shared roles, and not a proof of a general statement about an arbitrary model.

\begin{figure}[tbp]
\centering
\includegraphics[width=\textwidth]{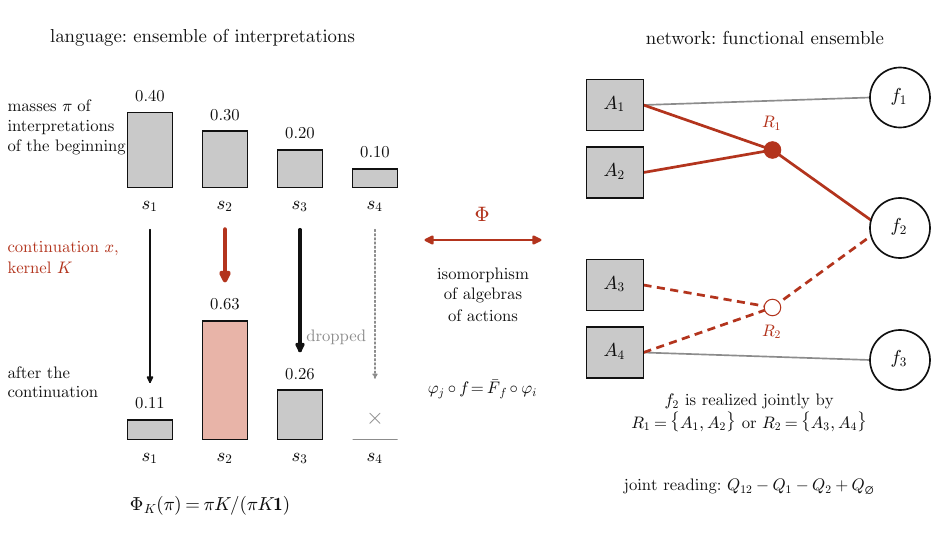}
\caption{Two ensembles. Left: an ensemble of interpretations of the beginning of a text; the continuation $x$ multiplies the masses by its likelihood, and after normalization $\Phi_K(\pi)$ some interpretations become more probable and one drops out. Right: a functional ensemble; one group takes part in several functions, and one function has different joint realizations. The correspondence of the algebras of actions is established by Theorem~\ref{p07:alg-A10}.}
\label{fig:ensembles}
\end{figure}

\paragraph{Extension of the internal correspondence to joint functional classes.}
Theorem~\ref{ltint:p07:g2-06} refers to invariant local representations and establishes their physical correspondence.
For the interacting ensembles of Chapter~\ref{p03b:chapter} (Definition~\ref{p03b:alg-ensemble}), the physical coordinates
of different realizations may differ even when all
essential joint responses coincide. In this case one can establish a
correspondence at the level of joint actions (Fig.~\ref{fig:ensembles}): the class of a state is its contextual class by joint responses, and not the coordinates of one site.

\begin{theorem}[Exact correspondence of functional actions]\label{p07:alg-A10}
Let $L_i$ be the covered external joint types and
$X_i$ the actual reached full states of the
declared histories. On them, there are fixed in advance sufficient
signatures, joint observations, and semantically consistent
contexts of Chapter~\ref{p03b:chapter}. Assume:
\begin{enumerate}
\item The independent linguistic target $s(z)$ of each reached
state is exactly recovered from its sufficient
actual signature; all declared observations
correspond to the external responses of the same label.
\item The actual actions and all their declared continuations
have definiteness and coverage consistent with the language.
The declared normal results have independent
target labels of the external operation. From each representative
of a defined class there is an admissible lift; all admissible
normal results belong to the required class.
\item Origin, causal use,
actual transfer, preservation of the other independent live data,
and the required statuses have been established, according to Chapter~\ref{sec:ltint-semantic-invariants}.
\end{enumerate}
Then on the given covering the contextual quotient of the actual
states has classes that coincide with the external semantic
classes. For $\varphi_i(s)=[z]$, $s(z)=s$, and the induced
actual actions $\bar F_f$ we have
\begin{equation}\label{p07:alg-A11}
 \varphi_j\circ f=\bar F_f\circ\varphi_i,\qquad
 \Phi(g\circ f)=\Phi(g)\circ\Phi(f).
\end{equation}
Here
\begin{itemize}
\item $z$ is a reached state, and $[z]$ is its class in the contextual quotient;
\item $s(z)$ is the independent linguistic target of the state $z$;
\item $\bar F_f$ is the action on the contextual quotient induced by the actual action that realizes the external action $f$;
\item $\Phi$ is the assignment to an external action $f$ of the induced action, $\Phi(f)=\bar F_f$.
\end{itemize}
Domains and identities are preserved. With full coverage of
the declared generators and their compositions, $\Phi$ is an
isomorphism of the generated covered algebras of actions.
\end{theorem}

\begin{proof}
The proof is given in Appendix~\ref{p07:alg-factor-proof}. The first condition
of the theorem establishes the correspondence of classes. The second gives
definiteness, lifting, and independence of the value from the representative.
The third ensures the execution of sequential actions
with actual transfer on the internal side.
\end{proof}

For a partial action $f$, the equality~\eqref{p07:alg-A11}
means coincidence of the domains $\operatorname{dom}\bar F_f
=\varphi_i(\operatorname{dom}f)$ on the covering and equality of the values
$\bar F_f(\varphi_i(s))=\varphi_j(f(s))$
for $s\in\operatorname{dom}f$ on this covering.

For saturated domains of deterministic actions, the
contextual descent of Chapter~\ref{p03b:chapter} is applied. For different domains of alternative
ways of computing, Theorem~\ref{p03b:alg-rel-desc} is used,
and for random actions on joint laws,
condition~\eqref{p03b:alg-C1}.
It is not required that one physical way of computing be available
for all representatives. The whole physical algebra is not identified
with the algebra of the language. Without the causal condition, the conclusion would be
a correspondence of observable responses, and not an internal homomorphism.

\subsection{A Single Learnable Witness}
\label{p07:existence}

Finite interpolation and its architectural realization are established by Theorems~\ref{ltint:p00:f16} and~\ref{ltint:p00:src:a11:thm:bridge}. Here we additionally require the joint realization of the semantic operations and of their causal use; it does not follow from the interpolation of external answers alone. This subsection proves the existence of one finite profile in which the conditions of the internal correspondence hold for the whole signature and the correct operation table is chosen by the expected risk (Theorem~\ref{ltint:p07:g2-09}). Then Lemma~\ref{ltint:p07:mass-error-lemma} estimates the accumulation of the error of the joint mass.

The next task is to show that the conditions of the internal correspondence can hold jointly for the whole finite signature, and not for individual convenient operations. We use the language of the full signature from Proposition~\ref{p01:t51}. Before training, we choose the term length bound $M_{\rm term}$, the profile capacity bound $M_{\rm profile}$, a sufficient finite architecture, the syntactic selectors, and the initial recognizers. In the notation of Proposition~\ref{p01:t51}, the quantity $M_{\rm term}$ equals $M$. For texts of the full signature, including the initial token BOS, the question, the answer, and the end of line, the capacity
\[
 M_{\rm profile}\geq M_{\rm term}+3
\]
suffices for predicting the symbol $\mathrm{EOS}$; if this symbol is also stored in the history, $M_{\rm profile}\geq M_{\rm term}+4$ suffices. All other declared histories must also fit in the profile.

An \emph{operation table} is an assignment of the values of all constructors of the signature on all their rows. It is precisely the operation tables that remain unknown. The structure of the computational blocks is given by the construction. The operation table is chosen from a finite family by the expected risk (Definition~\ref{p04:o1}). The attainability of the parameters of these blocks by gradient descent from an arbitrary initial point is not studied here.

For the permutation composition task, Wang et al.~\cite[Theorems~4, 7--8]{pci-wang2025composition} establish the expressibility by a transformer and give guarantees of gradient training under staged presentation or mixing of examples of different depths. Their theoretical result refers to an encoder, a particular task, special output heads, and training schemes. In our setting something else is essential: the joint realization of a partial typed signature, actual substitutions, and the transfer of joint laws. The following theorem does not assert convergence of descent over the whole weight space.

\begin{theorem}[Existence and learning of the operations of the full signature]
\label{ltint:p07:g2-09}
For each finite many-sorted partial algebra of Chapter~\ref{sec:p01} and each finite term length bound $M_{\rm term}$ that permits observation of all single-use tuples, there exist a single finite causal profile and a finite family of tables $H$ of the whole signature with the following properties.
\begin{enumerate}
\item \emph{Exact reference.} In the profile with identity normalization, the working representations are actually formed and are read in the standard way. On all declared admissible natural and consistent mixed histories, the pointwise output equals $e_{f^+(s)}$, and the output for a formed joint object equals $B_i m_i$. Here
\begin{itemize}
\item $e_s$ is the unit code of the class;
\item $f^+$ is the strict totalization.
\end{itemize}
The required roles and transfers are preserved; all constructors are covered.
\item \emph{Choice of the table by the expected risk.} The correct table $h_*\in H$ is the unique minimum of the expected risk, equal to the expectation of the sum of the negative logarithms of the token probabilities of one text, among the tables, if incorrect candidates exist. The lower bound of the gap is
\begin{equation}\label{p07:risk-gap}
 \delta=\mu_{\min}\lambda\log 3>0.
\end{equation}
Here:
\begin{itemize}
\item $\mu_{\min}>0$ is the minimal weight of a diagnostic probe;
\item $0<\lambda\leq1$ is the common share of the conditional mass of the answers ``yes'' and ``no'' in each diagnostic probe;
\item $\log$ is the natural logarithm.
\end{itemize}
For independent identically distributed texts, the empirical risk minimizer almost surely selects $h_*$ from some sample size on.
\item \emph{Normalized profile.} In one sufficient finite dense profile with pre-RMSNorm, $\varepsilon>0$, and fixed RoPE, the exact reference is uniformly approximated on the declared compact natural and mixed domains, including all marked representations and actual readings, with the deviation of the risk of each table smaller than $\delta/4$. The empirical choice in the prepared finite family still almost surely eventually yields $h_*$. With a strict margin, the discrete classes and the causally distinguishable substitutions on a finite separable domain are preserved. Continuous probabilistic representations and laws are only approximated.
\end{enumerate}
\end{theorem}
\begin{proof}
The details are given in Appendix~\ref{p07:witness-proof}.

\textit{Item~1.} The common deterministic kernel~\eqref{p07:mass-matrix} is used, and not a special formula for each type. The postfix parse determines the completion addresses of the operands. Causal attention with zero queries and keys and a single initial token BOS gives the positional signal $1/(i+1)$ by Proposition~\ref{ltint:p00:bos}. Obtaining the absolute position from the causal mask and the initial token is proved in~\cite[Theorem~1, App.~C.1]{p07-kazemnejad2023}; the inverse width of a selector with an initial token was computed earlier in~\cite[App.~B.1]{p07-weiss2021}, and the same device is used in~\cite{p07-hayakawa2025}. The marked value blocks return the actual earlier representations; finite fully connected transformations apply the deterministic kernel and write the result into a fresh register. Induction over the phases preserves all roles that are still needed. The compilation of prespecified programs into a transformer with labeled coordinates and tabular fully connected transformations is known from Tracr~\cite[Sec.~3, Appendix~D.1--D.3]{g10-lindner2023}. Here we additionally require the choice of the unknown semantic tables by the expected risk and the preservation of the declared mixed histories and joint masses.

\textit{Item~2.} Each incorrect table differs in at least one row observed by Proposition~\ref{p01:t51}. Let the true result of this row be $u$ and the candidate one be $v$, with $u\ne v$. In the full language there are two different questions: about the equality of the result $u$ and about the equality of the result $v$. The probabilities of the answer ``yes'' in the true and candidate laws for the first question are $3/4$ and $1/4$, and for the second they are $1/4$ and $3/4$. The relative entropy equals $\log(3)/2$ in each case; the common background multiplies each contribution by $\lambda$. Both questions have weight at least $\mu_{\min}$, and the remaining summands are nonnegative. This gives~\eqref{p07:risk-gap}. The simultaneous convergence of all empirical risks follows from the strong law of large numbers and the finiteness of the family.

\textit{Item~3.} The compensated RMSNorm of small hidden states uniformly approximates the identity transformation on a compact set. SiLU after rescaling uniformly approximates ReLU. A finite composition, including the physical substitutions, preserves uniform convergence. One profile is chosen for all tables and declared histories. The continuity of the NLL on the positive support and the approximation of zero probabilities by finite logits preserve a gap greater than $\delta/2$. The strict margin of the separating probes preserves the discrete classes and the causally distinguishable results of substitutions.
\end{proof}
In the exact reference, the joint mass has already been formed at the input of the corresponding segment. For natural ambiguous manifestations, that is, occurrences of expressions reached in texts (Definition~\ref{ltint:p06:g6-01}), a finite prespecified catalog of such masses with separating text probes is admissible. The learning of an arbitrary hidden posterior distribution from raw text has not been proved.

In the approximate profile, the mass at each step is computed with a local error. Since the step matrix does not increase the $\ell_1$ norm, the local errors add up but are not amplified.

\begin{lemma}[Accumulation of the error of the joint mass]
\label{ltint:p07:mass-error-lemma}
Let the following be given:
\begin{itemize}
\item $\widehat m_i$ --- the actually approximated mass after step $i$;
\item $\epsilon_i$ --- an upper bound of the local defect relative to $B_i\widehat m_i$ on the actually reached input.
\end{itemize}
If the admissibility of the messages is preserved,
\begin{equation}\label{p07:mass-error}
 \|\widehat m_\ell-m_\ell\|_1
 \leq \|\widehat m_0-m_0\|_1+\sum_{i=1}^{\ell}\epsilon_i.
\end{equation}
\end{lemma}
\begin{proof}
We have $\|B_i\|_{1\to1}=1$, and the triangle inequality is applied at each step.
\end{proof}
Normalization at small mass requires separate control.

This result concerns the choice of tables in a prepared finite family by minimization of the ordinary NLL; it is not a convergence theorem for gradient training over the whole weight space. In the normalized profile, the following are not asserted: exact invariance of continuous representations, the exact absence of all bypass paths, or stability in finite machine arithmetic. Transfer to an arbitrary LayerNorm, to tying of input and output weights, or to an arbitrary prespecified profile is not assumed. The question of going beyond a prespecified length differs in principle from the finite construction: special restrictions of positional embeddings in length generalization are studied in~\cite[version~v1, Sec.~IV, Definition~3 and Theorems~1--2]{g10-chen2025positions}. This comparison refers to the version of the preprint that was read, and not to a later journal edition. In closely related experimental studies, compositional use and its change are observed under interventions~\cite{p07-tang2026}; these experiments are not used as a proof of the existence of our full signature.

\subsection{Correspondence in Text Generation}
\label{p07:generation}

The established correspondences also apply to sequential generation, if the conditional law is updated in the standard way and the coverage conditions are preserved. We use the joint measure and the law after observing a prefix from Theorems~\ref{ltint:p00:f14} and~\ref{ltint:p00:src:a10:thm:posterior}; preservation of the semantic correspondence requires an additional condition on the actual updates. This subsection proves the autoregressive correspondence (Theorem~\ref{ltint:p07:g2-10}), then establishes the availability of natural joint operations (Lemma~\ref{ltint:p07:availability}) and describes the relation of actual histories under calibrated transitions (Lemma~\ref{ltint:p07:calibrated}).

In text generation, both the language and the model refine their continuation law after each token. If the continuation laws coincide before generation, and in both cases the refinement is a conditional probability, then the laws coincide after any positive prefix.

\begin{theorem}[Autoregressive correspondence]
\label{ltint:p07:g2-10}
Let the external state $s_0$ and the model state $z_0$ have the same continuation law on the declared horizon. Let $D_a$ be the external refinement after the token $a$, and let $U_a$ be the standard update of the model. With a common decoder, EOS, and horizon, on positive prefixes
\begin{align*}
 P_{D_a s}(w)&=\frac{P_s(aw)}{P_s(a)},\\
 Q_{U_a z}(w)&=\frac{Q_z(aw)}{Q_z(a)}.
\end{align*}
Here
\begin{itemize}
\item $w$ is the residual continuation;
\item $P_s$ is the continuation law of the external state $s$;
\item $Q_z$ is the continuation law of the model state $z$;
\item $B(E\mid w)$ is the stochastic kernel of observation of a structural event $E$ from the full text.
\end{itemize}
Then the following statements hold.
\begin{enumerate}
\item The prefix probabilities and the continuation laws after them coincide.
\item On a distinguishable covered quotient, the behavioral correspondence is preserved.
\item For any common independently specified stochastic kernel $B(E\mid w)$ of observations of the full text,
\[
 \Pr_\theta(E\mid z_0)=
 \sum_w Q_{z_0}(w)B(E\mid w)
 =\sum_w P_{s_0}(w)B(E\mid w).
\]
\item If the conditions of Theorem~\ref{ltint:p07:g2-06} hold on the actual subsequent acts, the internal correspondence is also preserved in its domain.
\end{enumerate}
\end{theorem}
\begin{proof}
The update formulas are the chain rule and~\eqref{p06:conditional}. \textit{Items~1 and~2.} Induction on the length of a positive prefix gives equality of the residual laws. \textit{Item~3.} With common EOS and horizon this gives equality of the laws of complete texts, and application of the same kernel gives equality of joint structural events. Both processes may use a common random choice of tokens. \textit{Item~4.} For the physical correspondence, the induction of Theorem~\ref{ltint:p07:g2-06} is applied.
\end{proof}
If the laws distinguish only the predictive factor (Definition~\ref{p01:d25}), the conclusion refers precisely to it. For an inexact law, for one diagnostic use we have the same bound as in Corollary~\ref{ltint:p07:g2-04}
\[
 \operatorname{TV}(P_d,Q_d)\leq
 \sqrt{\frac{\Delta}{2\mu(d)}}.
\]
The monotonicity of the total variation under a single kernel bounds the difference of the probabilities of a structural event by the same quantity, which does not exceed one after truncation. Rare conditional prefixes require a separate estimate of the weight. From the equality of the generation law it does not follow that a complete plan was written in advance, or that a particular group of elements is used.

\paragraph{Availability of natural joint operations.}
To apply a semantic operation to a natural manifestation, one must present a continuation in which this operation is used. The following lemma shows that a continuation available for one of two manifestations with the same residual law is available for the other as well.

\begin{lemma}[Availability of natural continuations]
\label{ltint:p07:availability}
\begin{enumerate}
\item For two manifestations with the same complete residual
law on the given horizon, every continuation $c$
of positive conditional mass is available to both and preserves
the correspondence of the residual laws after refinement.
\item On a finite chain of refinements,
each positive conditional mass preserves the naturalness
of the new full prefix.
\end{enumerate}
\end{lemma}
\begin{proof}
Both items follow from the chain rule of conditional probability
and Proposition~\ref{p01:t28}.
\end{proof}
This concerns the continuation presented,
and not a guarantee that the model will happen to generate it.
For an arbitrary constructor, an independently established
family context with an actual admissible use
from each representative is required; the existence of individual positive
uses does not ensure this. Under the causal certificates
of Chapter~\ref{sec:ltint-semantic-invariants}, these natural actions give an actual lift.

A sequence of actions is executed on the actual intermediate states. If each individual transition carries the class of a state to the correct class, then the whole sequence carries the class of the input to the class prescribed by the composition of the actions.

\begin{lemma}[Calibrated transitions]
\label{ltint:p07:calibrated}
Let $\pi$ assign to an actual state its class. An actual transition $x\to y$ of an action $f$ is called \emph{calibrated} if
$\pi(y)=f(\pi(x))$. Let every actual transition be calibrated, and let a finite word of actions
$w=(f_1,\ldots,f_n)$ be given.
\begin{enumerate}
\item The projection of the relation of actual histories of the word $w$
is contained in the graph of $f_n\circ\cdots\circ f_1$.
\item Let the composition $f_n\circ\cdots\circ f_1$ be defined on each input class of the declared domain.
Then equality on this domain holds exactly when
there exists at least one complete actual history from
each of its input classes.
\end{enumerate}
\end{lemma}
\begin{proof}
\textit{Item~1} is induction on the actual intermediate
states. \textit{Item~2} is the reverse inclusion along an existing history.
\end{proof}
This is a weaker coverage than a lift from every physical
representative by Theorem~\ref{p03b:alg-rel-desc}.
Gluing the transitions of different representatives without an actual
consistent history is insufficient.

\subsection{Homomorphism Defect}
\label{p07:structural-score}

The exact correspondence established in Theorem~\ref{ltint:p07:g2-06} specifies a target that can be approached in training. To study this approach, a measure is needed that accounts not only for the correctness of natural predictions, but also for the actual formation, reading, and transfer of semantic representations. The term ``structural compositionality'' is used in~\cite{p07-lepori2023} in an experimental study of modular execution of subtasks by means of subnetwork extraction. Their criterion is not identical to the homomorphism defect given below. Here we measure the preservation of the operations of an independently specified language by the actual computations of one model. This subsection introduces the trial catalog and the discrepancy vectors (Definitions~\ref{ltint:p07:catalog} and~\ref{ltint:p07:discrepancy}), the homomorphism defect (Definition~\ref{ltint:p07:asym-score}), and the functional defect (Definition~\ref{p07:alg-DF}), and gives the simplest estimates for them.

Consider, for example, the statements: ``Anna handed the key to Pete. Pete hung the same key on the hook with the room number and made an entry in the log.'' When inferring Pete's probable official role, the already recognized events, the shared participant, and the identity of the key matter. If the parse is ambiguous, the joint mass of alternatives is preserved, and not a product of separate probabilities. When the use is tested, the previously formed representation of one value is changed, the independent data of the recipient are preserved, and the dependent roles are changed consistently. The possibility of reading the source words again is not prohibited. What is essential is whether a change of the transmitted value leads to a corresponding change of the result, including the representation available to the next act.

The defect is measured on a previously fixed set of trials. Each trial belongs to one history of uses and has its own weight, so the set determines which operations enter the measure and to what extent.

\begin{definition}[Trial catalog]
\label{ltint:p07:catalog}
Before training, a finite profile (Definition~\ref{ltint:p00:f01}), a signature of semantic operations, a horizon, and the following data are fixed:
\begin{itemize}
\item $H$ --- a finite set of histories;
\item $\mu_h>0$ --- the weight of a history $h\in H$, with $\sum_h\mu_h=1$;
\item for each history $h$, a finite family of \emph{trials} with indices $j$ and positive weights $\lambda_{hj}$, where the sum of $\lambda_{hj}$ over $j$ equals one.
\end{itemize}
These data together are called the \emph{trial catalog}. The histories include all declared constructors, sequential uses, consistent mixed substitutions, and trials of definiteness.
\end{definition}

The natural part of the choice of histories and their weights rely on the law of the language and on the labeled hierarchies of Chapter~\ref{sec:p01}. When there are several occurrences, the rule for choosing the occurrence is established in advance. The weight of a trial is not a natural probability assigned to an artificial text.

Let $\theta_t$ be the actual parameters after $t$ training steps in the sense of Definition~\ref{p04:o2}. For all trials at this step the same parameters are used. The rules of marking, extraction, matching of representatives, and carrying out admissible interventions are fixed independently of the success of the trial. Roles that were omitted in training are not excluded from the catalog. In a sequential trial, the next act is executed on the actually obtained state without returning to the natural reference representation.

Each trial compares the actual result with the target and expresses the discrepancy by a vector of norm at most one. The form of the vector depends on what is tested: a law, a representation, or the presence of a mandatory link.

\begin{definition}[Discrepancy vector]
\label{ltint:p07:discrepancy}
In each trial a \emph{discrepancy vector} $y_{hj}(\theta_t)$ of norm at most one is chosen.
\begin{itemize}
\item For a probabilistic law, we take the difference of the actual and target laws divided by $\sqrt{2}$. Natural answers, joint alternatives, and separating uses under substitutions are tested.
\item For formation and transfer, we take the difference $v$ of the actual representation and the corresponding reference natural representation in the ports of the recipient. The normalized vector equals $v/\sqrt{1+\|v\|^2}$. Together with the required representation, the preserved shared roles and live data are tested. The metric is transported along with a consistent change of coordinates.
\item The omission of a necessary carrier, the absence of an admissible transfer, or an incorrect definiteness are accounted for by a unit \emph{failure flag} of the corresponding trial. When a mandatory link of the whole history is absent, unit flags are assigned to all its trials. A correctly reproduced semantic $\bot$ counts as a success, whereas physical non-executability by itself does not count as $\bot$.
\end{itemize}
\end{definition}

The conditions of origin of the representation, actual reading, and transfer from Chapters~\ref{c5:chapter}--\ref{sec:ltint-semantic-invariants} and Definition~\ref{ltint:p07:g2-05} apply. For different classes, separating probes are required, and for an essential operand, meaningful substitutions with fixed independent arguments. The correctness of a single answer after the representation is removed does not certify the reading of its value. If Lemma~\ref{ltint:p07:g2-07} is applied instead of a direct comparison of physical representations, membership in the image and a common reader with a consistent residual are required; for a nonzero defect, a stable reverse distinction is also required. The presence of a duplicate representation or the possibility of a bypass does not by itself lower the score.

The homomorphism defect is the weighted mean of the squares of the discrepancies over the whole catalog. It equals zero exactly when all trials of the catalog are passed exactly, and it equals one when all trials have failed.

\begin{definition}[Homomorphism defect]
\label{ltint:p07:asym-score}
For a fixed catalog we define
\begin{align}
 e_t(h)&=\sum_j\lambda_{hj}\|y_{hj}(\theta_t)\|^2,\notag\\
 c_t(h)&=1-e_t(h),\notag\\
 \mathcal C_t&=\sum_h\mu_h c_t(h),\notag\\
 D_t&=1-\mathcal C_t=\|Y_t\|^2,\label{p07:asym-score}
\end{align}
where
\begin{itemize}
\item $e_t(h)$ is the mean square of the discrepancy of the history $h$ at step $t$;
\item $Y_t=Y(\theta_t)$ is the vector of all discrepancies with the multipliers $\sqrt{\mu_h\lambda_{hj}}$.
\end{itemize}
When the whole history fails, the rule of unit flags stated above applies.

The quantity $D_t$ is called the \emph{homomorphism defect} on the declared trial catalog. The complement $\mathcal C_t\in[0,1]$ is used only as an auxiliary notation in estimates.
\end{definition}

The condition $D_t\leq\varepsilon$ bounds the mean square of the normalized defect over the trials by the quantity $\varepsilon$. Here $\varepsilon$ bounds the mean square, and not its root. This condition by itself does not mean convergence in the limit.

\begin{example}
Let the catalog contain one history of weight $\mu_h=1$ and two trials with weights $\lambda_{h1}=\lambda_{h2}=1/2$. In the first trial the target law is $(1,0)$ and the actual one is $(1/2,1/2)$; the squared norm of the discrepancy vector equals $\bigl((1/2)^2+(1/2)^2\bigr)/2=1/4$. In the second trial a necessary carrier is absent, and the failure flag gives the squared norm~$1$. Then $e_t(h)=5/8$, the homomorphism defect is $D_t=5/8$, and $\mathcal C_t=3/8$.
\end{example}

A small mean defect bounds the share of bad histories and the discrepancy of each individual trial, but with a multiplier inverse to its weight.

\begin{lemma}[Estimates by histories and trials]
\label{ltint:p07:individual}
For any $u>0$ and any trial $(h,j)$,
\begin{align}
 \sum_{h:e_t(h)\geq u}\mu_h&\leq\frac{D_t}{u},\qquad u>0,\notag\\
 \|y_{hj}(\theta_t)\|^2&\leq\frac{D_t}{\mu_h\lambda_{hj}}.\label{p07:asym-individual}
\end{align}
\end{lemma}
\begin{proof}
Both estimates follow immediately from the nonnegativity of the summands in~\eqref{p07:asym-score}.
\end{proof}
For $D_t=0$ on the full declared coverage, the trials of the exact Theorem~\ref{ltint:p07:g2-06} hold. A zero error on a part of the signature does not certify the preservation of the omitted operations. In particular, a good mean score with a small weight of some history does not guarantee the accuracy of that history.

\paragraph{Functional defect on the same catalog.}
The defect $D$ of Definition~\ref{ltint:p07:asym-score} accounts,
among other things, for discrepancies of physical representations. On the same
catalog we single out the error of reproducing joint functions: it accounts for the observable laws and the mandatory statuses, but not for the coordinates of representations.

\begin{definition}[Functional defect]\label{p07:alg-DF}
Let a previously declared finite catalog $H$ be given with all
original weights $\omega_{hj}=\mu_h\lambda_{hj}>0$
and weight sum one. The losses of the trials are defined as follows.
\begin{itemize}
\item For a comparable probabilistic observation
we set $e^F_{hj}=\|q_{hj}-p_{hj}\|^2/2$, where $q_{hj}$ is the actual law and $p_{hj}$ is the target law.
\item For a mandatory absent formation, use,
transfer, erroneous failure, or incorrect definiteness,
a unit loss is retained with the corresponding original weight,
taking into account the rule of failure of the whole history.
\item For a provided and correctly executed undefined
action, the status loss equals zero.
\item An unverified row has a separate status of unknown
and is not declared successful.
\end{itemize}
The \emph{functional defect} is the quantity
\[
 D_F=\sum_{h,j}\omega_{hj}e^F_{hj}.
\]
On an unverified row the actual loss is unknown;
in estimation its conservative upper bound equals one.
\end{definition}
$D_F$ does not by itself include the deviation of functionally
equivalent physical coordinates from one chosen representation.
In the general case $D_F$ and $D$ may differ. For the application of
Theorem~\ref{ltint:p07:g2-06}, physical checks are also required.
The comparison of hidden joint laws is admissible only
under conditions~\eqref{p06:alg-F6}; otherwise the
observable factor is compared.

\begin{example}
Let in a transfer trial the actual representation differ from the reference one by a vector $v\ne0$, while all observable laws and statuses coincide with the target ones. Then the contribution of this trial to the homomorphism defect equals $\omega_{hj}\|v\|^2/(1+\|v\|^2)>0$, and its contribution to the functional defect equals zero.
\end{example}

On successful rows the functional defect is estimated through the natural risk and through a proven bound on the deviation of a mixed input from the natural support. The \emph{natural support} of a trial is the natural state with which the actually reached mixed input is compared.

\begin{lemma}[Signature error through the natural risk]
\label{ltint:p07:fun-signature}
Let the natural support of a history $h$ contain at most $m$ covered
probabilistic observations with weights not below $w_{\min}$, and let $L_{Z(h)}$ be the natural excess risk on this support.
\begin{enumerate}
\item The signature error on the support satisfies the estimate
$e^0_h\leq C_h\sqrt{L_{Z(h)}}$ with
$C_h\leq\sqrt{2m/w_{\min}}$.
\item Let the actually reached mixed input be connected with
the support by a proven bound $\mathcal B_h$ of the full response
by Chapter~\ref{p03b:chapter}. Then on successful comparable rows
\begin{equation}\label{p07:alg-A7}
 D_{\rm fun}^{\rm raw}
 \leq2\sum_h\mu_h C_h^2L_{Z(h)}
       +2\sum_h\mu_h\mathcal B_h^2 ,
\end{equation}
where $D_{\rm fun}^{\rm raw}$ is the unnormalized sum
of the squares of the signature errors with their established weights.
\end{enumerate}
\end{lemma}
\begin{proof}
\textit{Item~1.} Pinsker's inequality and the chain rule for KL give the estimate of the signature error. \textit{Item~2} is an immediate consequence of
$(e^0_h+\mathcal B_h)^2\leq2(e^0_h)^2+2\mathcal B_h^2$.
\end{proof}
Below, the second summand is estimated through proven
physical and cost bounds on the corresponding domains;
its smallness is not assumed by itself. No actually obtained
intermediate input is replaced by the reference one.

\subsection{Cost of Execution and Cost of Acquisition}
\label{p07:acquisition-price}

As a general framework for comparing ways of execution, we use the analysis of resource rationality of Lieder and Griffiths~\cite{ltint-lieder2020}. In the transformer considered here, the repeated use of a lower semantic unit (Definition~\ref{c5:target}) creates a possibility of saving: the formation of its value has already been paid for in the acquisition of other constructions, and for a new consumer it may be cheaper to obtain a ready representation than to recompute it from the words. However, the presence of such a possibility and the direction of the actual training step are different statements. This subsection introduces the saving at execution (Definition~\ref{ltint:p07:asym-economy}) and, separately, the cost of acquisition, that is, the cost of changing the parameters (Lemma~\ref{ltint:p07:contrast}).

One and the same requirement of a history can be fulfilled in two ways: by reading a previously formed value or by computing it anew. The saving at execution shows by how much the first way is cheaper than the second in the current model.

\begin{definition}[Saving at execution]
\label{ltint:p07:asym-economy}
For a history $h$ and the current model, compare two admissible ways of fulfilling the same requirement while preserving the other declared functions and a consistent quality. The following are considered:
\begin{itemize}
\item $K_t^{\mathrm{read}}(h)$ --- the infimum of the cost over the class of ways that read a previously formed value;
\item $K_t^{\mathrm{new}}(h)$ --- the infimum of the cost over the class of ways that compute the value anew.
\end{itemize}
The cost includes the necessary connection, transfer, and preservation of the representation; common expenses are counted once. When comparability has been established, the admissible classes are nonempty, and the infima are finite, the \emph{saving at execution} is the quantity
\begin{equation}
 G_t(h)=[K_t^{\mathrm{new}}(h)-K_t^{\mathrm{read}}(h)]_+ .
 \label{p07:asym-execution-gap}
\end{equation}
Here $[a]_+=\max(a,0)$ is the positive part of a number. If comparability has not been established, a positive saving for this history is not considered proved; in estimates that use $G_t$, the zero lower bound may be taken for it.
\end{definition}

The quantity $G_t$ is the positive part of the difference of the costs of two ways of execution, and not an independent principle of optimality or an opportunity cost. It refers to execution within the declared resource contract of Chapter~\ref{c5:chapter} (Definition~\ref{c5:price}). It is not an additional term of the expected risk. In particular, a positive saving in the sensitivity and scale of representations does not mean a decrease in the number of dense operations. The cost minimum also remains an independent condition.

For gradient training we consider separately the \emph{cost of acquisition}, that is, the cost of changing the independent parameters: the squared norm of an admissible correction in the Euclidean metric of Definition~\ref{p04:o2}. The following lemma compares two contributions to one contrast along their common direction.

\begin{lemma}[Comparison of two contributions along a common direction]
\label{ltint:p07:contrast}
Let $a$ and $b$ be the projections of the gradients of two contributions to one contrast onto the space of admissible changes. The difference of the derivatives of these contributions in the direction $a+b$ equals $\|a\|^2-\|b\|^2$.
\end{lemma}
\begin{proof}
The difference of the derivatives equals the difference of the inner products of $a$ and $b$ with the vector $a+b$; the mixed inner products cancel.
\end{proof}
For a finite small step, this is a statement about first-order increments. It does not assume independence of the parameters of the two contributions. The actual use of a value is determined by donor probes, and not by one such decomposition. The effects of joint training and the bias toward reuse of features have been studied, in particular, for diagonal linear and one-layer ReLU networks in~\cite{p07-lippl2024}; conclusions for these models do not transfer automatically to a transformer.

Thus, a step of full gradient descent is determined by the expected risk of next-token prediction. The squared norm of the correction to the parameters serves as a measure of the cost of acquisition. In estimate~\eqref{p07:asym-directed}, the error of a history $h$ enters with the weight $\mu_h G_t(h)$, which accounts for its original weight and the saving at execution. Mixed trials do not enter the training risk. As Proposition~\ref{ltint:p07:asym-64} shows, a positive saving is compatible with the persistence of the transfer error in the limit of training.

\subsection{Change of the Homomorphism Defect During Training}
\label{p07:trajectory}

Training decreases the expected risk, whereas the homomorphism defect does not enter the risk. To relate them, the vector of trials is divided into a part accessible through the expected risk and a remainder (Definition~\ref{ltint:p07:XV}). Lemma~\ref{ltint:p07:natural-part} estimates the first part through the excess risk, Proposition~\ref{ltint:p07:asym-59} estimates the defect along the trajectory, and Lemma~\ref{ltint:p07:overlap} shows how repeated use affects this estimate.

\begin{definition}[Natural and residual parts of the vector of trials]
\label{ltint:p07:XV}
Decompose the vector of trials
\[
 Y(\theta)=X(\theta)+V(\theta).
\]
The \emph{natural part} $X$ is defined by blocks of trials.
\begin{itemize}
\item For a natural row of a probabilistic trial, that is, a trial on a natural prefix, we include in $X$ its normalized prediction error with the weight of the trial; if there is no failure, in this block $X=Y$.
\item In a trial of a mixed probabilistic law whose independent target is the law of the corresponding natural donor row, we include in $X$ the prediction error on this natural row with the same weight and normalization.
\item For trials that have no such natural row, including direct checks of representations, we set $X=0$.
\end{itemize}
Under a failure flag the rule for computing $X$ does not change: the flag enters $Y$, and does not replace the natural probabilistic error in $X$. The \emph{residual part} is $V=Y-X$.
\end{definition}

Thus $X$ measures the part of the error that is accessible through the expected risk, and $V$ includes the discrepancy between the transferred and the natural results, the physical representations, and the requirements that do not enter this risk. The quantity $V$ is not merely the error of recomputation.

The natural part is estimated through the excess risk. For this a coefficient is needed that compares the weights of the trials assigned to a natural prefix with the probability of this prefix in the law of the language.

\begin{lemma}[Natural part of the defect]
\label{ltint:p07:natural-part}
Denote $\Delta_t=R(\theta_t)-R_B$, where $R_B$ is given in Definition~\ref{p04:o1}. For each natural prefix $x$, let $w_x$ be the total weight of the next-symbol trials assigned to it. The constant $\kappa$ is chosen as follows.
\begin{itemize}
\item If only such rows are present, one may take $\kappa=\max_x w_x/P(x)$.
\item When continuation laws are added, the total coefficients over common descendant prefixes are accounted for (Lemma~\ref{p04:risk-prefix} and Theorem~\ref{p04:ladder-L}).
\item If the natural component is absent, we take $\kappa=0$.
\end{itemize}
Then
\begin{equation}
 \|X_t\|^2\leq\kappa\Delta_t .
 \label{p07:asym-natural}
\end{equation}
\end{lemma}
\begin{proof}
For a normalized difference of two distributions, the squared norm does not exceed the square of the total variation, which by Pinsker's inequality is at most half of the KL. For the continuation law, the corresponding estimate follows from Theorem~\ref{p04:ladder-L} on the hierarchy. Summation with the previously specified weights gives~\eqref{p07:asym-natural}; the chosen constant is conservative.
\end{proof}

The residual part changes only together with the parameters. If its change at each step is bounded by the length of the step and a jump, then the total change is estimated through the decrease of the risk, since the sum of the squared step lengths of gradient descent is bounded by this decrease.

\begin{proposition}[Estimate of the defect along the trajectory]
\label{ltint:p07:asym-59}
Let the conditions of Lemma~\ref{p04:o4} hold, and let $\eta$ be the step of gradient descent (Definition~\ref{p04:o2}). On the segment of each step $t$, the change of $V$ is bounded by
\[
 b_t\|\theta_{t+1}-\theta_t\|+j_t,\qquad b_t,j_t\geq0.
\]
Here
\begin{itemize}
\item $b_t$ is the bound of the sensitivity of $V$ to the parameters on the segment of the step;
\item $j_t$ is the bound of the jumps of $V$ on the segment of the step.
\end{itemize}
In particular, on a smooth segment it suffices that $\|DV\|\leq b_t$ and $j_t=0$; for a piecewise smooth change, $j_t$ includes the sum of the norms of the jumps. Then for any $l<T$
\begin{equation}
 \sqrt{D_T}\leq
 \sqrt{\kappa\Delta_T}+\|V_l\|
 +\sqrt{2\eta(\Delta_l-\Delta_T)\sum_{t=l}^{T-1}b_t^2}
 +\sum_{t=l}^{T-1}j_t .
 \label{p07:asym-path}
\end{equation}
\end{proposition}
\begin{proof}
Lemma~\ref{p04:o4} gives $\sum_{t=l}^{T-1}\|\theta_{t+1}-\theta_t\|^2\leq2\eta(\Delta_l-\Delta_T)$. We sum the estimates of the change of $V$, apply the Cauchy--Schwarz inequality to the products $b_t\|\theta_{t+1}-\theta_t\|$, and then apply~\eqref{p07:asym-natural}.
\end{proof}

To estimate the cost of changing $V$, control of the derivative over all admissible parameter directions is required. If $\|DV(\theta_t)\|_{\mathrm{op}}\leq b_t$ on these directions, then for any correction $u$ with $\|DV(\theta_t)[u]\|=1$ we have $1\leq b_t\|u\|$. For $b_t>0$ this gives the lower bound $\|u\|^2\geq 1/b_t^2$, and for $b_t=0$ a unit change is impossible to first order. An estimate of the increment along the actual step does not by itself give such a conclusion. In estimating $b_t$, the changes of the reference representations, of the residual, and of all shared parameters are accounted for. For smooth segments this quantity can be estimated through the differentials of the standard operators, without assuming the correctness of the mixed answer. For jumps, the corresponding part of the error must be accounted for separately.

\paragraph*{The influence of several uses.}
The sensitivity of $V$ is composed of the sensitivities of the individual histories. If the histories are sensitive to different directions of the parameters, then their contributions to the total sensitivity are averaged, and not added.

\begin{lemma}[Sensitivity under several uses]
\label{ltint:p07:overlap}
Let $V_h$ be the block of $V$ without the multiplier $\sqrt{\mu_h}$ (the internal weights $\lambda_{hj}$ are retained). Assume that for each parameter direction $u$
\[
 \|DV_h u\|\leq B\|P_h u\|+\xi\|u\|,
\]
where
\begin{itemize}
\item $P_h$ is the orthogonal projector onto the parameter directions to which the remaining computation of the history $h$ is sensitive;
\item $B,\xi\geq0$ are constants common to all histories.
\end{itemize}
Then
\begin{equation}
 \|DV\|\leq B\sqrt{\left\|\sum_h\mu_hP_h\right\|}+\xi .
 \label{p07:asym-overlap}
\end{equation}
\end{lemma}
\begin{proof}
We apply the triangle inequality in the direct sum over $h$ and the equality
$\sum_h\mu_h\|P_hu\|^2=\langle u,(\sum_h\mu_hP_h)u\rangle$.
\end{proof}
For $k$ equally weighted requirements with $\|\sum_hP_h\|\leq m$ we obtain $B\sqrt{m/k}+\xi$. Disjoint spaces give $m=1$, and identical nonzero projectors give $m=k$. Thus repeated use creates a quantitative advantage under bounded overlap of the directions, and not by itself. A common bypass that uses the same set of parameters for all requirements may have no such advantage.

\subsection{Cost of Acquisition and an Estimate of the Defect}
\label{p07:learning-economy}

In the previous estimate the sum of the sensitivities may grow with the number of steps. We obtain an estimate that holds on the whole trajectory up to a local minimum, by comparing the cost of the accessible improvement of the natural prediction with the cost of changing the residual discrepancy $V$. Theorem~\ref{ltint:p07:asym-60} gives this estimate, Lemma~\ref{ltint:p07:progress-equiv} rewrites its main condition through the gradient, and the remarks after it show how the quantitative conditions are verified.

The proof uses a known estimate of the length of the trajectory of gradient descent under the Polyak--{\L}ojasiewicz condition: see~\cite[Theorem~9 and Appendix~B]{p07-gupta2021}. Here the condition on the gradient is derived from the cost of the accessible improvement, and the length estimate is applied locally to the change of the homomorphism defect.

The main condition of the theorem says that at every point there exists a cheap correction of the parameters that decreases the excess risk by an amount of the same order as the remaining excess. Then the descent converges quickly, its trajectory is short, and the residual part $V$ has time to change only little.

\begin{theorem}[Gradient training under a comparison of the cost of acquisition]
\label{ltint:p07:asym-60}
The count starts from step $l$. Let $R$ satisfy the conditions of Lemma~\ref{p04:o4} on a convex domain of independent weights, let $\Delta=R-R_B\geq d\geq0$, and let $V$ be Lipschitz with the constant $1/\sqrt J$, $J>0$. Denote $L=\Delta-d$. Here
\begin{itemize}
\item $d$ is the attainable level of the excess risk;
\item $L$ is the excess of the excess risk over this level;
\item $J>0$ is the quantity inverse to the square of the Lipschitz constant of the residual part $V$.
\end{itemize}
Assume that at each point of the domain with $L>0$ there exists an admissible tangent correction $u$ of all independent parameters with
\begin{align}
 DR[u]&\leq-L,\notag\\
 \|u\|^2&\leq K L,\qquad K>0 .
 \label{p07:asym-progress}
\end{align}
For a comparison with the acquisition by a common reader, it suffices to present such a correction in its admissible directions; the actual optimizer is not restricted to these directions.

Let the closed ball of radius $4\sqrt{K L_l}$ centered at $\theta_l$ lie inside the admissible domain, let the estimates hold in its neighborhood with a margin for the full next step, and let $K$ be increased if necessary so that
\[
 q=1-\frac{\eta}{2K}\in[0,1),\qquad
 s=4\sqrt{\frac KJ}.
\]
Set
\[
 F=\sqrt{\kappa d}+\|V_l\|+s\sqrt{L_l}.
\]
Then the following statements hold.
\begin{enumerate}
\item The actual gradient descent converges to a configuration trained in the sense of Definition~\ref{p04:o5} with $\Delta_\infty=d$, and
\begin{align}
 L_T&\leq q^{T-l}L_l,\notag\\
 \sqrt{D_T}&\leq\sqrt{\kappa d}+\|V_l\|
       +s\sqrt{L_l}+(\sqrt\kappa-s)\sqrt{L_T}.
 \label{p07:asym-growth}
\end{align}
\item For $s<\sqrt\kappa$ the right-hand side of~\eqref{p07:asym-growth} decreases together with $L_T$; an explicit nonincreasing upper bound is obtained by replacing $\sqrt{L_T}$ with $q^{(T-l)/2}\sqrt{L_l}$.
\item The limit $\mathcal C_\infty$ exists.
\item If $F<\|X_l\|-\|V_l\|$, then the defect strictly decreases between the start and the limit:
\begin{equation}
 \mathcal C_\infty-\mathcal C_l
 \geq(\|X_l\|-\|V_l\|)^2-F^2>0.
 \label{p07:asym-strict}
\end{equation}
\end{enumerate}
\end{theorem}
\begin{proof}
See Appendix~\ref{p07:asym-training-proof}.
\end{proof}
The second statement is a decrease of the guaranteed upper bound of the defect, and not monotonicity of $\mathcal C_t$ at each step.

If the admissible corrections form a linear subspace, condition~\eqref{p07:asym-progress} is equivalent to a lower bound for the norm of the projection of the gradient onto this subspace.

\begin{lemma}[Progress condition through the gradient]
\label{ltint:p07:progress-equiv}
Let $L>0$, let the admissible corrections form a linear
subspace $E$, let $P_E$ be the orthogonal projection onto $E$, and let $g_E=P_E\nabla R$. Then condition~\eqref{p07:asym-progress}
is equivalent to $\|g_E\|^2\geq L/K$.
\end{lemma}
\begin{proof}
For necessity,
we apply the Cauchy--Schwarz inequality to $\langle g_E,u\rangle$.
In the reverse direction we take $u=-Lg_E/\|g_E\|^2$. Then $DR[u]=-L$
and $\|u\|^2\leq KL$.
\end{proof}
For all available directions of the parameter space,
$g_E=\nabla R$. In a concrete profile it is checked separately
which corrections are available to the common reader, taking into account
all its uses. For the passage from the length of the trajectory to an estimate of
the defect, the Lipschitz condition on $V$ is used.

\begin{remark}[Verification of the quantitative conditions]
\label{ltint:p07:progress-check}
Condition~\eqref{p07:asym-progress} gives an upper bound for the cost of one accessible improvement of the expected risk. For example, consider the table $Z$ of natural logits and an attainable reference table $Z^0$ of risk $R_B+d$. If for the actual differential one can solve
\[
 DZ[u]=Z^0-Z,\qquad \|u\|^2\leq K L,
\]
then~\eqref{p07:asym-progress} follows from the convexity of the cross-entropy in the logits. Sufficient are the estimate $\|Z^0-Z\|^2\leq M L$, the membership of the right-hand side in the image of the differential under consideration, and a lower bound $\sigma>0$ for its nonzero singular values: then $K=M/\sigma^2$ is suitable. For a common reader, the differential is taken jointly over all its applications. The zero directions are not inverted. With a mandatory EOS, the exact target table may have no finite logits; in that case one uses condition~\eqref{p07:asym-progress} with an attainable local level $d$, or the finite estimate~\eqref{p07:asym-path}.

When $1/\sqrt J$ is estimated by~\eqref{p07:asym-overlap}, the term $s\sqrt{L_l}$ can be bounded above by
\[
 4B\sqrt{KmL_l/k}+4\xi\sqrt{KL_l}.
\]
For fixed $B,K,L_l$ and bounded $m$, the first term decreases with the number of equally weighted uses. The second accounts for the remaining common directions. The already existing discrepancy $\|V_l\|$ is retained in the guarantee: the repetition of uses does not automatically eliminate bypasss that have already formed.
\end{remark}

\subsection{A Probabilistic Estimate of the Defect}
\label{p07:learning-probability}

The probabilities of texts and the probabilities of the initial parameters have different natures. This subsection first transfers the estimate of Theorem~\ref{ltint:p07:asym-60} to a random start of training (Corollary~\ref{ltint:p07:asym-61}). Then it estimates the functional error of a whole history: through a direct contract for a mosaic (Proposition~\ref{ltint:p07:mosaic}), through a general quantitative bound (Theorem~\ref{p07:alg-J2}), and by groups of the catalog (Proposition~\ref{ltint:p07:groups}). Finally, Theorem~\ref{p07:alg-J6} shows when, at a nonzero error, the discrete functional factor is recovered exactly.

Let $\nu$ be the law of the initial independent parameters, specified before training. After the start is chosen, full gradient descent is deterministic. For $l>0$ the image of $\nu$ under the same training process is used. We assume the measurability of the rules for choosing representations and trials.

If the conditions of Theorem~\ref{ltint:p07:asym-60} hold for almost all starts and the initial discrepancies are small on average, then by Markov's inequality its conclusion holds with high probability.

\begin{corollary}[Probabilistic estimate of the decrease of the defect]
\label{ltint:p07:asym-61}
Let the general conditions of Theorem~\ref{ltint:p07:asym-60} with the same constants be established for all starts except a set of measure at most $\delta_0$, and let $L_l\leq H_0$ on this domain. For a fixed reference table $X^0$, let
\[
 \mathbb E_\nu\|V_l\|^2\leq m_V,\qquad
 \mathbb E_\nu\|X_l-X^0\|^2\leq m_X.
\]
For $v,x>0$ set
\begin{align}
 F_0&=\sqrt{\kappa d}+v+4\sqrt{KH_0/J},\notag\\
 B_0&=\|X^0\|-x-v,\notag\\
 \delta&=\delta_0+m_V/v^2+m_X/x^2.
 \label{p07:asym-prob-parameters}
\end{align}
Here
\begin{itemize}
\item $v$ and $x$ are the chosen thresholds for $\|V_l\|$ and $\|X_l-X^0\|$;
\item $F_0$ is an upper bound for the quantity $F$ of Theorem~\ref{ltint:p07:asym-60} on the good event;
\item $B_0$ is a lower bound for the difference $\|X_l\|-\|V_l\|$ on the good event;
\item $\delta$ is the total measure of the exceptions.
\end{itemize}
If $B_0>F_0$ and $\delta<1$, then with probability at least $1-\delta$ simultaneously
\begin{align}
 \mathcal C_\infty&\geq1-F_0^2,\notag\\
 \mathcal C_\infty-\mathcal C_l&\geq B_0^2-F_0^2>0.
 \label{p07:asym-prob}
\end{align}
\end{corollary}
\begin{proof}
Markov's inequality for the squared norms and the estimate of the probability of a union of exceptions give, with probability at least $1-\delta$, the conditions of the theorem, $\|V_l\|\leq v$, and $\|X_l-X^0\|\leq x$. On this event $\|X_l\|-\|V_l\|\geq B_0$ and $F\leq F_0$. We apply~\eqref{p07:asym-growth}--\eqref{p07:asym-strict}. Independence of the events is not required.
\end{proof}

\begin{remark}[Verification on a ball of starts]
\label{ltint:p07:ball}
In particular, the conditions can be verified on one ball of starts. Let $\mathbb E_\nu\|\theta_0-\bar\theta\|^2\leq m$. In the ball of radius $r$ around $\bar\theta$ we establish $L_0\leq H_0$, and we verify the conditions on the risk and the operators up to radius $r+4\sqrt{KH_0}$ with a margin for a step. For $l=0$ we take $X^0=X(\bar\theta)$, $v=\|V(\bar\theta)\|+r/\sqrt J$ and $x=r\,\operatorname{Lip}(X)$, with positive upper bounds when the quantities are zero. Then for~\eqref{p07:asym-prob} it suffices to exclude a set of measure $\delta=m/r^2$ by a single application of Markov's inequality under the same condition $B_0>F_0$. For centered independent deviations, $m$ can be taken as the sum of the variances. The share of successful internal connections is not assumed; estimates on the declared law of starts are necessary.
\end{remark}

\paragraph{A joint estimate for a whole history.}
Let $G_h=F_n\circ\cdots\circ F_1$ be the full actual
composition of one declared history. Its input includes
all necessary source data, donors, and shared roles,
and the output signature includes all required intermediate
and final observations with the original weights.
For alternative admissible executions, all declared ways
are taken into account; a random action specifies
a joint law. If the natural histories and the mixed
full inputs satisfy the joint cost contract
of Chapter~\ref{c5:chapter} (Definition~\ref{c5:price}), its bounds are applied directly to $G_h$.
The sensitivity is measured for the whole response, and not necessarily
as a sum of the sensitivities of individual paths.
Smallness of the physical spread at each site is not required.
At the same time, the separate checks of formation, reading, transfer,
and failure on the required segments are not replaced by the final answer.

A \emph{mosaic} is an admissible assembly of the full mixed input of a history from representations and residuals taken from the runs of several natural sources, as in the physical assembly of donors after Proposition~\ref{c5:alg-I11}. For a mosaic with a natural support of the same format (Definition~\ref{p03b:alg-joint}), the deviation of the full response is estimated through the deviations of the assembled representations and residuals from the reference ones.

\begin{proposition}[Direct contract for a mosaic]
\label{ltint:p07:mosaic}
Let an arbitrary admissible mosaic be given with an actual natural
support $y$ of the same joint format, and let it be proved on actual full pairs that
\begin{equation}\label{p07:alg-I19}
 \|G(J^h,R^h)-G(J(y),R(y))\|
 \leq L'_J\|J^h-J(y)\|+L'_R\|R^h-R(y)\|+j_h .
\end{equation}
Here
\begin{itemize}
\item $J^h$ and $R^h$ are the assembled representation and residual of the history $h$, and $J(y)$ and $R(y)$ are the same quantities of the support;
\item $L'_J,L'_R$ are the constants of the contract;
\item $j_h$ is a proved bound of the jump; it is not required
that $(J(y),R^h)$ be an admissible intermediate state.
\end{itemize}
Under a common Lipschitz estimate of the full action one may take
$L'_J=L'_R$, $j_h=0$; for a composition, the actual
pairwise bounds are applied. Let $J_e^h=J_e(x_e^J(h))$ and
$R_e^h=R_e(x_e^R(h))$ be obtained from natural sources
by an actually permitted assembly, let the common blocks be counted once,
and let the metric be a consistent direct sum.
Set $M_J^2=\sum_h\mu_h\|J^h-J(y(h))\|^2$ and
$J_{\rm jump}^2=\sum_h\mu_hj_h^2$, and denote by $\kappa_R$ the spectral constant
of the residual donor pairs of Chapter~\ref{c5:chapter}. The quantity $B_{\rm act}$ is the weighted sum of the squared deviations of the actual full response, as in Proposition~\ref{c5:alg-I11}.
\begin{enumerate}
\item The following estimate holds:
\begin{equation}\label{p07:alg-I20}
 \sqrt{B_{\rm act}}\leq L'_JM_J+
    L'_R\sqrt{\kappa_R}\|R\|_\mu+J_{\rm jump}.
\end{equation}
\item Under an additionally proved cost contract with the same
constants $L'_J,L'_R$ and cost $\mathcal C'$,
\begin{equation}\label{p07:alg-I21}
 \sqrt{B_{\rm act}}\leq L'_JM_J+
    \sqrt{\kappa_R}\frac{\mathcal C'-a}{1-\alpha}
    +J_{\rm jump}.
\end{equation}
\end{enumerate}
\end{proposition}
\begin{proof}
Both items follow from the triangle inequality in $L^2$ and the spectral bound
of Proposition~\ref{c5:alg-I11}.
\end{proof}
$M_J$ can also be bounded
by the spectral form of the corresponding pairs on the semantic
subspace. The cost estimate~\eqref{p07:alg-I21} is applicable
if the same constants $L'_J,L'_R$ are used in the estimate of the response and in the definition of the cost.
If the constants do not coincide,
the direct estimate~\eqref{p07:alg-I20} is applied.
The case without a support is considered below. The absence of a mandatory
operation is accounted for by the failure rule.

A general estimate of the transfer of a finite law in terms of stepwise differences is established by Proposition~\ref{ltint:p00:f15}. Below, the estimate refers to a fixed catalog of actual trials, including mixed ones, and separately controls the absence of a natural semantic support. The error of a trial is decomposed into three parts: the error of the natural support, the deviation of the response from the response of the support, and the difference of the targets.

\begin{theorem}[General quantitative bound of the functional error]\label{p07:alg-J2}
On a fixed group of actually executed comparable
probabilistic observations, choose natural supports $n(h)$
not by the correctness of predictions. Let
\begin{itemize}
\item the total weights of the supports
be at most $c$ times the natural weights;
\item $L_N$ be the corresponding natural excess of risk;
\item $r_h$ be a proved bound of $\|q_h-q_{n(h)}\|$ for the full response;
\item $s_h=\|p_h-p_{n(h)}\|$ be the difference of the independent targets.
\end{itemize}
Then
\begin{equation}\label{p07:alg-J2-eq}
 \sqrt{\sum_h\omega_h\|q_h-p_h\|^2}\leq
 \sqrt{2cL_N}
 +\sqrt{\sum_h\omega_h r_h^2}
 +\sqrt{\sum_h\omega_h s_h^2}.
\end{equation}
For an actual common affine output reading
$q=\operatorname{softmax}(Wa+b)$ one may take
$r_h=\|W(a_h-a_{n(h)})\|\leq\|W\|\|a_h-a_{n(h)}\|$.
For nonlinear actions, their proved
pairwise operator contract is applied. Without a stronger estimate,
for probability vectors one may take $r_h=\sqrt2$.
\end{theorem}
\begin{proof}
The proof is given in Appendix~\ref{p07:alg-bound-proof}.
\end{proof}
The last bound is unconditional, but does not guarantee a small error.
If the natural support belongs to another class,
the summand with $s_h$ accounts for the difference of the targets.
In the absence of a comparable natural observation, the unit normalized
bound remains. Hidden physical data
are not recovered from this estimate alone.

The catalog is divided into disjoint groups by the kind of proved coverage, and for each group the strongest contract proved for it is applied. The group $N$ is covered by natural observations, the group $A$ contrastively (Chapter~\ref{c4:chapter}), the group $E$ by the cost contract of Chapter~\ref{c5:chapter}, and the group $P$ by the physical checks of Chapter~\ref{sec:ltint-semantic-invariants}.

\begin{proposition}[Summary bound by groups of the catalog]
\label{ltint:p07:groups}
For each group of the same previously specified catalog
the following estimates hold.
\begin{enumerate}
\item On a naturally covered group $N$ one has directly
$D_i^{\rm raw}\leq2c_i L_i$ by Chapter~\ref{sec:ltint-semantic-invariants}.
\item On a contrastively covered group $A$,
\eqref{c4:alg-E12}, \eqref{c4:alg-F8}, and \eqref{c4:alg-H5} are used.
For a common affine reading the remainder is defined by
$C_i=H_i^+D_i^{\rm feat}$,
$U_i=(I-H_iH_i^+)D_i^{\rm feat}$,
$T_i^*=L_i^*C_i$ for the same target:
$r_i\leq\sqrt{2L_i/\mu_i}\|C_i\|+\|T_i^*+W_iU_i\|_F$.
A zero remainder requires proved contrastive coverage.
\item For a group $i\in E$ denote by $K_i^{\mathrm{exec}}$
the cost of execution $\mathcal C$ of Chapter~\ref{c5:chapter}.
If the cost estimate covers jointly the set of consistent
donors and the whole actual composition,
Proposition~\ref{c5:alg-I11} gives
\begin{equation}\label{p07:alg-J3}
 \sqrt{D_i^{\rm raw}}\leq\sqrt{2c_i L_i}
       +\frac{\sqrt{\kappa_i}}{1-\alpha_i}(K_i^{\mathrm{exec}}-a_i).
\end{equation}
For a more general mosaic, the proved
terms~\eqref{c5:alg-I16} or \eqref{p07:alg-I21} are added.
Without neutral removal, the auxiliary
budget of Chapter~\ref{c5:chapter} is applied under its own conditions.
\item For groups $i\in P$ with physical coverage, the
estimate~\eqref{p06:rr-S} and the corresponding theorems on operators are applied.
The additional remainders $E_i$ are accounted for explicitly.
\item On disjoint groups with
consistent scales, with zero additional
contrastive and mosaic remainders,
\begin{align}
 D_{\rm fun}^{\rm raw}\leq&
 \sum_{i\in N}2c_iL_i+
 \sum_{i\in A}C_{i,0}^2L_i\nonumber\\
 &+\sum_{i\in E}\left(\sqrt{2c_iL_i}
       +\frac{\sqrt{\kappa_i}(K_i^{\mathrm{exec}}-a_i)}{1-\alpha_i}\right)^2
 +\sum_{i\in P}(\sqrt{2c_iL_i}+E_i)^2 .
 \label{p07:alg-I18}
\end{align}
Here $C_{i,0}$ is the proved risk coefficient of the corresponding
contrastive group, not the cost of execution.
\end{enumerate}
\end{proposition}
\begin{proof}
Items~1--4 are the indicated results of Chapters~\ref{c4:chapter}--\ref{sec:ltint-semantic-invariants} applied to the corresponding group. Item~5 is obtained by summing the estimates of items~1--4 over disjoint groups.
\end{proof}
Nonzero remainders and uncovered mass are not excluded,
but are accounted for by the general bound.

For the full continuation law, instead of independent
token marginals we use a chain estimate of the perturbation of
conditional kernels. The general principle and uniform estimates are known
from~\cite[Theorems~1--2 and Lemma~1]{p01-abate2014}; for
approximate probabilistic bisimulation of finite traces
see~\cite[Theorems~4--5]{ltint-alg-bian2017}. In our finite
catalog we retain the error averaged over the target prefixes,
without replacing it by a uniform constant.

\begin{lemma}[Chain estimate of the total variation]
\label{ltint:p07:chain-tv}
Let $p,q$ be the conditional continuation kernels of the language and of the model, let $P,Q$ be the laws of texts that they generate on the horizon $n$, and let $P_k$ be the law of prefixes of length $k$ under $P$. Then
\begin{equation}\label{p07:alg-J4}
 \operatorname{TV}(P,Q)\leq
 \sum_{k=0}^{n-1}\mathbb E_{c\sim P_k}
 \operatorname{TV}(p(\cdot|c),q(\cdot|c)).
\end{equation}
Here the end of the text and the failure status are accounted for, and
$q$ is defined on the required prefixes by the actual contract.
\end{lemma}
\begin{proof}
We successively add and subtract
$P_kq$ and cancel the TV under one kernel.
\end{proof}
For an observable function of the joint law the same
cancellation is applied; for a hidden law,
\eqref{p06:alg-F6} with a positive singular scale.

\begin{remark}[Accounting for unverified links]
\label{ltint:p07:unknown-rule}
When computing an upper bound, one first checks the mandatory
links of each history. If the absence of such a link is established,
the contribution of the whole history to $D_F$ equals $\mu_h$. If the presence of a link
has not yet been checked, the same mass $\mu_h$ is accounted for in the upper bound,
retaining the status of unknown. In both cases the weights of the individual
trials of this history are not added again. Only after
all mandatory links have been confirmed is an unverified local
trial accounted for separately with its original weight $\omega_{hj}$.
\end{remark}

If the sum of the proved upper bounds is smaller than a threshold determined by the smallest weight of a block and the distance between the signatures of different classes, then each sufficient block of observations indicates the correct discrete class. Then on the discrete classes the correspondence of functional actions holds exactly, although the probabilities still contain an error.

\begin{theorem}[Exact discrete functional factor at a nonzero error]\label{p07:alg-J6}
On a full fixed catalog, let $\mathcal E$ be
obtained by summing the proved normalized
upper bounds over disjoint groups.
The observable quadratic bound is divided by two
and truncated by the full mass of the group; for a mandatory failure
or any unverified row, the whole
original weight is accounted for, subject to the rule of Remark~\ref{ltint:p07:unknown-rule} for the whole history.
Unknown status and established failure are distinguished.

For each sufficient block of observations $B$ we introduce
$w_B=\sum_{j\in B}\omega_j$ and
\[
 d_B(P,Q)^2=\sum_{j\in B}
       \frac{\omega_j}{w_B}\frac{\|P_j-Q_j\|^2}{2}.
\]
Let
\begin{itemize}
\item $\gamma_{\rm norm}>0$ be the minimum of the pairwise distances
between the signatures of distinct independently specified discrete classes
(separability of each sufficient block is assumed)
in the corresponding metric;
\item $w_*>0$ be the minimum of the masses
of all required sufficient blocks and of the weights of all
mandatory status checks, including the certification of mandatory
rows. For a mandatory observation without a separate status check,
its own weight is accounted for in determining $w_*$. The weights of the original
catalog do not change.
\end{itemize}
Then the following statements hold.
\begin{enumerate}
\item $0\leq D_F\leq\mathcal E\leq1$.
\item If
\begin{equation}\label{p07:alg-J6-eq}
 \mathcal E<w_*\min(1,\gamma_{\rm norm}^2/4),
\end{equation}
then all sufficient blocks uniquely identify
the correct discrete class; there are no absent or
uncertified mandatory rows.
\item Let~\eqref{p07:alg-J6-eq} hold, and let the causal conditions of Chapter~\ref{sec:ltint-semantic-invariants} be established,
as well as correct definiteness, sufficiency of the full catalog
for all declared normal executions, and an actual lift
from each representative. Then
\[
 \varphi_j\circ f=\bar F_f\circ\varphi_i,\qquad
 \Phi(g\circ f)=\Phi(g)\circ\Phi(f)
\]
on the covered discrete quotient.
\end{enumerate}
\end{theorem}
\begin{proof}
The proof is in Appendix~\ref{p07:alg-bound-proof}.
\end{proof}
Overlapping sufficient blocks may use
the same trials, but they are counted once in $D_F$.
For the included essential pairs, with a corresponding
independent gap,
Proposition~\ref{p06:alg-A8} applies.
At a nonzero error the discrete factor may be
coarser than the factor of exact equality of contextual responses.
Exact joint probabilistic laws require
a zero corresponding defect or exact
descent of the kernel. For continuous domains without a positive
gap, a quantitative approximation remains.
A mathematical classification is not an external
physical decoder and does not create an inaccessible action.

\subsection{Directed Change of the Homomorphism Defect}
\label{p07:directed-growth}

The comparison of the cost of acquisition gives estimates along the whole trajectory. We now establish sufficient conditions under which a decrease of the defect at the next step can be related to a positive saving at execution of operations that have not yet been acquired. Theorem~\ref{ltint:p07:asym-62} gives a differential condition for such a decrease, Corollary~\ref{ltint:p07:asym-63} describes the limiting defect, Proposition~\ref{ltint:p07:directed-contract} weakens the condition of the theorem, and Lemma~\ref{ltint:p07:rank} shows what limits the verification of the conditions for all directions.

The more weight a history has and the larger its saving at execution, the more important its error is for the estimate. The error weighted by the saving
\[
 S_t=\sum_h\mu_hG_t(h)e_t(h)
\]
adds up the errors of the histories $e_t(h)$ (Definition~\ref{ltint:p07:asym-score}) with the weights $\mu_hG_t(h)$, where $G_t(h)$ is the saving at execution (Definition~\ref{ltint:p07:asym-economy}). The desired estimate has the form
\begin{equation}
 \mathcal C_{t+1}-\mathcal C_t\geq a S_t-r_t,
 \qquad a>0,\quad r_t\geq0,\quad \sum_t r_t<\infty .
 \label{p07:asym-directed}
\end{equation}
Here $a$ is the coefficient of directed decrease of the defect, and $r_t$ is a summable remainder of step $t$. The estimate admits individual deteriorations and bypasss.

The following theorem compares two vectors in the parameter space: the gradient of the natural risk and the differential of the trials in the direction of the actual defect. If they are consistent, and the readings of the trials are sufficiently changeable where the saving is positive, then a step of gradient descent decreases the defect.

\begin{theorem}[Differential condition for the decrease of the defect]
\label{ltint:p07:asym-62}
On a smooth segment of the actual trajectory of full gradient descent set
\[
 U=DY,\qquad
 Z=(\sqrt{P(x)}\,\ell_x)_x,\qquad A=DZ,\qquad
 z=(\sqrt{P(x)}(q_x-p_x))_x.
\]
Here
\begin{itemize}
\item $\ell_x$ are the natural logits, $q_x$ is the current prediction, and $p_x$ is the target law on the prefix $x$;
\item $D$ before a map denotes the differential with respect to all independent parameters, including shared applications.
\end{itemize}
By Lemma~\ref{p04:o3} the gradient is $g=\nabla R=A^*z$.

Let $T$ be a fixed linear map from the space of weighted trials to the space of natural errors, specified in advance by matching the trials with natural rows (repeated representations of one row are matched once). Set $w=z-TY$ and $B=T^*A-U$.

At the steps under consideration assume that for the vector of actual discrepancies $u=Y_t$
\begin{align}
 \|B^*u\|&\leq\rho\|U^*u\|,\notag\\
 \|U^*u\|^2&\geq m\sum_h G_t(h)\|u_h\|^2,
 \qquad 0\leq\rho<1,\quad m>0.
 \label{p07:asym-forms}
\end{align}
Here $u_h$ is the weighted block of one history. In addition, let $\|A^*w\|\leq b_t$, $\sum_tb_t^2<\infty$, let the gradient of the function $D=\|Y\|^2$ be Lipschitz with a common constant $M$ on the segments of the steps, and let the conditions of Lemma~\ref{p04:o4} hold.

Then~\eqref{p07:asym-directed} holds with
\begin{align}
 a&=\eta(1-\rho)m,\notag\\
 r_t&=\frac{\eta b_t^2}{1-\rho}
       +\frac{M\eta^2}{2}\|g_t\|^2 .
 \label{p07:asym-remainder}
\end{align}
For piecewise smooth routes, a finite beginning can be discarded, and separately proved summable losses at the changes of route can be included in $r_t$. For arbitrary jumps this estimate is not established.
\end{theorem}
\begin{proof}
See Appendix~\ref{p07:asym-training-proof}.
\end{proof}

The first condition~\eqref{p07:asym-forms} compares the action of the natural training signal and of the differential of the trials in the direction of the actual defect. The second requires sufficient changeability of the readings of the trials in this direction when the difference of costs is positive. Both conditions are used only on the vector $Y_t$. Their validity for all $u$ of a previously specified space of trials that contains the possible $Y$ is sufficient, but not necessary. For example, the second condition for all $u$ follows if for any vector $v$ of the space of trials one can solve
\[
 Ud=(\sqrt{G_t(h)}\,v_h)_h,\qquad \|d\|\leq\|v\|/\sqrt m .
\]
It suffices to take the inner product with $u$ and the maximum over unit $v$. If all natural rows are contained in the trials with positive weights and without failures, their exact extraction in $T$ makes it possible to obtain $w=0$. But if the actual defect is concentrated on a separate mixed row, the first condition may be violated. In verification for all $u$, the space of trials may be narrowed only by independently established dependencies of the graph. A positive $G_t$ ensures neither of the two comparisons.

The quantity $G_t(h)$ is taken from the comparison of admissible ways of
execution by Definition~\ref{ltint:p07:asym-economy}.
In the second inequality~\eqref{p07:asym-forms} it relates the difference of
costs to the sensitivity of the trials to a change of the parameters.
The subsequent summation is applicable to any nonnegative weights
for which this lower estimate holds. When the theorem is applied
to the saving, one must justify the inequality for the established
differences of costs through the differential of the actual computation
with a common constant $m$ on the segment of training under consideration.

If estimate~\eqref{p07:asym-directed} holds on the whole trajectory, then the errors weighted by the saving are summable. Therefore the error of each history with a stably positive saving tends to zero.

\begin{corollary}[Limiting defect under directed decrease]
\label{ltint:p07:asym-63}
Let~\eqref{p07:asym-directed} hold along the trajectory. Then the following statements hold.
\begin{enumerate}
\item The limit $\mathcal C_\infty$ exists and
\[
 \sum_t S_t\leq
 \frac{1-\mathcal C_0+\sum_t r_t}{a}.
\]
\item For each history of positive weight for which $\liminf_tG_t(h)>0$, we have $e_t(h)\to0$.
\item If the total weight of such histories equals $p$, then $\mathcal C_\infty\geq p$.
\item If $\liminf_tG_t(h)>0$ for every history $h\in H$, then $p=1$ and $\mathcal C_\infty=1$.
\item A strict decrease of the defect relative to the start follows, for example, when $a\sum_tS_t>\sum_t r_t$.
\item If $G_t(h)\geq g_0>0$ for all histories and steps, then, decreasing $a$ if necessary so that $ag_0\leq1$, we obtain
\begin{equation}
 D_t\leq (1-ag_0)^t D_0+
 \sum_{j<t}(1-ag_0)^{t-1-j}r_j\longrightarrow0 .
 \label{p07:asym-geometric}
\end{equation}
\item If all conditions are established on one event of starts of measure at least $1-\delta$, the conclusions of items~1--6 hold simultaneously with the same probability.
\end{enumerate}
\end{corollary}
\begin{proof}
See Appendix~\ref{p07:asym-training-proof}.
\end{proof}

\paragraph{A more general sufficient directed contract.}
The condition of Theorem~\ref{ltint:p07:asym-62} compares the norms of two maps. For the conclusion a weaker requirement suffices: that the natural signal and the differential of the trials be consistent in direction, although their scales may differ.

\begin{proposition}[Directed contract]
\label{ltint:p07:directed-contract}
In the notation of Theorem~\ref{ltint:p07:asym-62}
set $C=A^*T$, $e=A^*(z-TY)$.
Let at $u=Y_t$ the following conditions hold:
\begin{align*}
 \langle U^*u,Cu\rangle&\geq c\|U^*u\|^2, &
 \|U^*u\|^2&\geq m\sum_hG_t(h)\|u_h\|^2,\\
 |\langle U^*u,e\rangle|&\leq b_t\|U^*u\|, &
 c,m&>0,\qquad\sum_t b_t^2<\infty,
\end{align*}
and also the conditions of smoothness and of the actual step of Theorem~\ref{ltint:p07:asym-62}.
\begin{enumerate}
\item The following estimate holds:
\begin{equation}\label{p07:rr-P}
 D_{t+1}-D_t\leq-\eta cm S_t+
 \eta b_t^2/c+(M\eta^2/2)\|g_t\|^2 .
\end{equation}
If the remainder is summable, the conclusion of Corollary~\ref{ltint:p07:asym-63}
is again obtained from it.
\item If
$\|U^*u-\lambda Cu\|\leq\delta\|Cu\|$ with
$\lambda>\delta\geq0$, one may take
$c=(\lambda-\delta)/(\lambda+\delta)^2$.
If $\|Cu\|^2\geq m_0\sum_hG_t(h)\|u_h\|^2$,
then $m=(\lambda-\delta)^2m_0$.
\item Let the natural block have the form $Y=Lz_Z$ with $L^*L=d^2I$, $d>0$,
on the required centered space, and let $Tu=i_Zv$ for
$u=Lv$. Then $Cu=A_Z^*v$ and $U^*u=d^2A_Z^*S_Zv$, where
$S_Z$ are the blocks of the softmax Hessian.
If $\mu I\preceq S_Z\preceq MI$ and
$\sigma\|v\|\leq\|A_Z^*v\|\leq\Lambda\|v\|$,
it suffices to take
$\lambda=d^2(\mu+M)/2$ and
$\delta=d^2(\Lambda/\sigma)(M-\mu)/2<\lambda$.
If $G_t(h)\leq G_{\max}$ with $G_{\max}>0$, one may take
$m=d^2\sigma^2\mu^2/G_{\max}$.
\item The interaction with other labeled samples is bounded by
\eqref{c5:rr-N}; if
$\|A_ZA_B^*z_B\|\leq\sigma b_t$, the last scalar
condition follows from the Cauchy--Schwarz inequality.
\end{enumerate}
\end{proposition}
\begin{proof}
The proof is given
in Appendix~\ref{p07:alg-directed-proof}.
\end{proof}
This condition is for an independently proved natural
observable block, and it is not a conclusion that the differentials of
arbitrary mixed trials coincide from the closeness of their values.
Even an exact linear relation of observations does not by itself
guarantee the norm premise of Theorem~\ref{ltint:p07:asym-62}.

\begin{example}
Consider a centered one-dimensional binary probabilistic block
with $Y=z/\sqrt2$, $T=\sqrt2 I$, and $w=0$. The eigenvalue of the Jacobian of
the softmax is $\lambda=2q(1-q)\in(0,1/2]$. Here
$U=(\lambda/\sqrt2)A$, so for $A^*u\ne0$
\[
 \frac{\|(T^*A-U)^*u\|}{\|U^*u\|}=2/\lambda-1\ge3 .
\]
The norm premise of Theorem~\ref{ltint:p07:asym-62} is violated, although the directions
of the natural and of the trial gradients are positively proportional.
This is exactly why the weakened contract is verified through directional
consistency, and not through coincidence of scales.
\end{example}

\paragraph{A rank restriction under verification for all directions.}
If the conditions of the theorem are verified not only on the actual defect vector, but on all vectors of the space of trials, then they require that the natural signal distinguish all directions with a positive saving. Therefore there are no more such directions than the rank of the differential of the natural logits.

\begin{lemma}[Rank restriction]
\label{ltint:p07:rank}
\begin{enumerate}
\item Let the estimates~\eqref{p07:asym-forms} be verified for all $u$
of the space of trials $E_Y$, and let $E_+\subseteq E_Y$ be a subspace on which
$\sum_hG_t(h)\|u_h\|^2\geq g_0\|u\|^2$, $g_0>0$. Then
\begin{equation}\label{p07:rr-E1}
 \|A^*Tu\|\geq(1-\rho)\sqrt{mg_0}\,\|u\|,\qquad u\in E_+.
\end{equation}
\item Under the conditions of item~1, $\dim E_+\leq\operatorname{rank}A\leq n$,
where $n$ is the dimension of the parameter space, and
$E_+\cap\ker T=\{0\}$.
\item For the directed contract of Proposition~\ref{ltint:p07:directed-contract}, at steps
with $S_t>0$ the vector $Y_t$ does not lie in the kernel of $T$.
\end{enumerate}
\end{lemma}
\begin{proof}
\textit{Item~1.} We have $A^*T=U^*+B^*$, and the reverse triangle
inequality is applicable together with both estimates~\eqref{p07:asym-forms}. \textit{Item~2} follows from~\eqref{p07:rr-E1}: on $E_+$ the map $A^*T$ is injective. \textit{Item~3.} If $TY_t=0$, then $CY_t=0$, and the scalar estimate of
consistency implies $U^*Y_t=0$. For $S_t>0$ this is incompatible
with the lower estimate for $\|U^*Y_t\|^2$.
\end{proof}
Under such a verification, independent mixed
directions that are not observed by the natural signal cannot be excluded
from $E_Y$ without an independently justified dependence.
Theorem~\ref{ltint:p07:asym-62} requires estimates only on the vector
$Y_t$, so it contains no dimension restriction.

\subsection{The Boundary of an Inference from the Saving at Execution}
\label{p07:execution-boundary}

The saving at execution and the cost of acquiring an internal connection must be distinguished. The following example shows that even when the lower and upper operations are acquired equally well and an economical reader is available, gradient descent may stop at a bypass realization. The example is formalized as Proposition~\ref{ltint:p07:asym-64}.

\begin{proposition}[The saving at execution does not determine the trajectory]
\label{ltint:p07:asym-64}
For the cost of reading of Chapter~\ref{c5:chapter} (Definition~\ref{c5:price}) there exist one finite smooth causal profile, one finite language with repeated distinguishing uses, and an open domain of starts of ordinary full gradient descent with the following properties.
\begin{enumerate}
\item With the same natural predictions and a fixed profile, the use of a previously computed representation has a strict cost advantage over recomputation.
\item The limits of training from this domain retain a nonzero error of the required transfer.
\end{enumerate}
Consequently, a positive saving at execution and Definition~\ref{p04:o5} do not imply~\eqref{p07:asym-directed} with a constant $a>0$ and a summable remainder.
\end{proposition}
\begin{proof}
The construction and the verification of the strict difference in cost are given in Appendix~\ref{p07:asym-obstruction-proof}.
\end{proof}

In the example, costs are compared in the sense of the sensitivity and scale of representations on the complete live boundary (Definition~\ref{ltint:p00:boundary}), and not by the number of attention operations. Moreover, for two mechanisms there is a smooth path of redistribution of weights along which all natural predictions are unchanged and the risk is stationary. The availability of such a path does not mean that gradient descent follows it.

The probability of falling into the domain of failure is estimated for a normal law of the initial weights. Let its center lie inside the indicated open domain, let the variance per coordinate be $\sigma^2$, and let $p_\theta$ be the dimension of the parameter space. If the ball of radius $r>0$ around the center lies in this domain, then the probability of failure is at least $1-p_\theta\sigma^2/r^2$. The estimate follows from Markov's inequality for the squared distance to the center. The center is chosen to verify a universal statement; this is not an estimate of the frequency of failures under a particular industrial initialization.

Thus the existence of a cheaper execution does not replace the conditions~\eqref{p07:asym-progress}, \eqref{p07:asym-forms}, or~\eqref{p07:training-consistency}. The example does not refute the directed effect during the acquisition of a connection in a domain where these conditions are proved.

\subsection{The Accommodation Homomorphism}
\label{p07:asymptotic}

We call \emph{accommodation} the process of restructuring the internal organization of a transformer under the influence of ordinary training. The term goes back to the notion of accommodation of cognitive schemas in Piaget~\cite{ltint-piaget1952}; here it refers to a change of the actual computational structures, and not to a special objective function or to a convergence assumed in advance. Internalization characterizes the acquisition of the semantic structure of the language, whereas accommodation characterizes the restructuring of the internal computational structures in the course of this acquisition. The semantic map of the language, which does not depend on the parameters, is preserved throughout training. The internal representations and the actual operators, on the contrary, may change. Therefore the asymptotic correspondence under study is regarded, in the course of accommodation, as a family of typed local maps with a vanishing defect, and not as an unchanging system of physical coordinates. The term ``asymptotic homomorphism'' is used, in particular, in the theory of operator algebras~\cite[p.~210, Definition~4.1.3]{p07-shtern2007}; here the accommodation homomorphism is introduced as an asymptotic internal correspondence of partial typed operations and verified physical representations arising in the process of accommodation, without transferring theorems on $C^*$-algebras.

This subsection defines the accommodation homomorphism (Definition~\ref{ltint:p07:asym-limit}), relates it to the homomorphism defect and to the limiting configuration of training, and then estimates the functional defect along the training trajectory (Proposition~\ref{ltint:p07:fun-accommodation}). The main theorem on the accommodation homomorphism is given in Section~\ref{p07:main-accommodation}.

In contrast to the exact correspondence of Definition~\ref{ltint:p07:g2-05}, at each finite training step the representations may be inexact, and individual links may be absent. The accommodation homomorphism requires only that all needed links appear from some step on, and that the discrepancy between the representation of the result and the result of the actual operation on the representations of the operands tend to zero.

\begin{definition}[Accommodation homomorphism]
\label{ltint:p07:asym-limit}
Let $\varphi_{t,q}$ denote the assignment of semantic classes of type $q$ and their physical realizations at step $t$ according to previously specified rules for choosing and matching sites. For finite $t$, the presence of all traced representations and exact matching are not assumed; the absence of a required link is accounted for as a failure. The assignment is given through local representations at the declared sites, and their equivalence in meaning does not identify the ways of physical realization. The following are considered:
\begin{itemize}
\item $F_{t,f}$ --- before exact descent, the actual segment on representatives that realizes the constructor $f$ at step $t$;
\item $d_{t,q}$ --- the distance in the ports of the recipient at step $t$.
\end{itemize}
The family $(\varphi_{t,q})$ is called an \emph{accommodation homomorphism} on the declared covering if three conditions hold.
\begin{enumerate}
\item For each necessary link, from some step on there are traceable representations and admissible trials.
\item In the limit, the distinguishability of classes, the definiteness, the shared roles, and the actual transfer are preserved.
\item For each defined constructor $\bar f$ and each declared history,
\begin{equation}
 \begin{split}
 d_{t,q}\bigl(&\varphi_{t,q}(\bar f(s_1,\ldots,s_n)),\\
 &F_{t,f}(\varphi_{t,q_1}(s_1),\ldots,
                  \varphi_{t,q_n}(s_n))\bigr)\longrightarrow0 .
 \end{split}
 \label{p07:asym-hom}
\end{equation}
\end{enumerate}
The comparison in~\eqref{p07:asym-hom} is made in the ports of the recipient and extends to all declared representatives and to recursively reached states. On undefined rows, limiting preservation of the provided $\bot$ and of the admissibility of the trial is required. For joint distributions, the joint law is checked.
\end{definition}

\begin{example}
Let a constructor $f$ transfer a class $s$ from one site to another without changing the class, let the representations at both sites at step $t$ equal the unit vector $e_s$, and let the actual transfer at step $t$ multiply the representation by $1-1/t$. Then the distance in condition~\eqref{p07:asym-hom} equals $\|e_s-(1-1/t)e_s\|=1/t$ and tends to zero, although at no finite step is the transfer exact. This is a special case of the third condition of the definition; the first two conditions are verified separately.
\end{example}

The homomorphism defect is related to the distances of Definition~\ref{ltint:p07:asym-limit} by an explicit formula. In a direct physical trial, denote by $\delta_{hj,t}$ the distance between the actual and the target representation in the ports of the recipient. The square of its normalized defect has the form
\[
 \|y_{hj}(\theta_t)\|^2=
 \begin{cases}
 \delta_{hj,t}^2/(1+\delta_{hj,t}^2),&\text{for an admissible trial},\\
 1,&\text{for a failure}.
 \end{cases}
\]
If the square of the normalized discrepancy equals $e<1$, then
$\delta_{hj,t}^2=e/(1-e)$. For a probabilistic trial
the Euclidean distance between the laws equals $\sqrt{2}\|y_{hj}\|$.
On a fixed finite catalog with positive weights,
the vanishing of all discrepancies is equivalent to $\mathcal C_t\to1$
by~\eqref{p07:asym-individual}. When the horizon is extended or
the weights are changed, a separate estimate of the coverage and of the weights is required.

The completeness of the trials refers to all declared operations,
sequential uses, and consistent mixed
substitutions. A numerical estimate by itself does not establish
the origin of the representations or the distinguishability of the semantic classes.
In the main Theorem~\ref{ltint:p07:main-accommodation}
we shall indicate which physical checks and separation conditions
make it possible to pass from the convergence of errors to an accommodation
homomorphism.

\begin{remark}[Limiting configuration]
\label{ltint:p07:limit-config}
If the parameters converge inside the admissible profile, all operations and extractions used are continuous in the limit, the routes are preserved or their limits are consistent, and the classes remain distinguishable, then in each act of a finite history one can pass to the limit. Induction on the actual acts preserves the shared roles and transfers. When~\eqref{p07:asym-hom} and the other requirements of the definition hold, the exact correspondence of Theorem~\ref{ltint:p07:g2-06} is obtained for the limiting network. Instead of the convergence of the parameters, the corresponding convergence of the representations, operators, and domains of their admissibility in consistent coordinates suffices. The single statement $\mathcal C_t\to1$ does not establish the convergence of weights or encodings. If $\mathcal C_\infty<1$, then the limiting defect is positive and the accommodation homomorphism on the full catalog is not established.
\end{remark}

\begin{remark}[A sequence of trained models]
\label{ltint:p07:model-sequence}
One may consider separately a sequence of trained models for which the bounds $F_0$ and $\delta$ in~\eqref{p07:asym-prob-parameters} tend to zero and the conditions of Corollary~\ref{ltint:p07:asym-61} hold. Then $1-\mathcal C_\infty$ converges to zero in probability, and on a common space of experiments, for summable $\delta$, almost surely: the probability of at least one exception after the index $n$ is at most the tail of the corresponding series. This is the index of a sequence of trained models, and not the number of a step of one model. For a conclusion about each trial, the conditions of the fixed catalog (or of a separate control of the weights) are retained, and for the physical homomorphism, the indicated requirements of distinguishability and transfer.
\end{remark}

\paragraph{Accommodation of joint functional actions.}
Consider on the same training trajectory by the expected risk
a fixed group $i\in E$ from~\eqref{p07:alg-J3}. Its functional defect is bounded by the natural risk and by the excess of the cost of execution over the lower bound, so along the trajectory it follows these two quantities.

\begin{proposition}[Functional defect along the training trajectory]
\label{ltint:p07:fun-accommodation}
At step $t$ denote the cost of execution in the group $i$ by
$K_{i,t}^{\mathrm{exec}}$, and its excess over the lower bound
$a_{i,t}$ by $\xi_t=K_{i,t}^{\mathrm{exec}}-a_{i,t}\geq0$. Let the constants $c,\kappa\geq0$, $0\leq\alpha<1$ be uniform in $t$, and let the additional discrepancies in~\eqref{p07:alg-J3} be absent.
\begin{enumerate}
\item The following estimate holds:
\begin{equation}\label{p07:alg-J8}
 \sqrt{D_{F,t}^{\rm raw}}
 \leq\sqrt{2cL_t}+\frac{\sqrt\kappa}{1-\alpha}\xi_t .
\end{equation}
\item If $L_t\to d\geq0$ and $\limsup \xi_t\leq \xi_*$, then
\begin{equation}\label{p07:alg-J9}
 \limsup D_{F,t}^{\rm raw}\leq
 \left(\sqrt{2cd}+\frac{\sqrt\kappa}{1-\alpha}\xi_*\right)^2 .
\end{equation}
\item Let, under the same cost rule with fixed
constants $L_J,L_R$ and admissible domains,
the full tables of natural physical states $Z$
and of actual joint responses $Y$ be Lipschitz in the parameters
along the segments under consideration with the constants $M_Z,M_Y$,
and let the orthogonal projectors onto the semantic space and the residual be fixed.
Then for $K_{\xi}=(L_J+L_R)M_Z+M_Y$
\[
 |\xi_t-\xi_l|\leq K_{\xi}\sum_{n=l}^{t-1}
                       \|\theta_{n+1}-\theta_n\|.
\]
\item Under the conditions of item~3 and of Theorem~\ref{ltint:p07:asym-60} for the corresponding
expected risk with the attained level $d$,
\begin{equation}\label{p07:alg-J10}
 \xi_t\leq \xi_l+4K_{\xi}\sqrt K\sqrt{L_l-d}.
\end{equation}
\end{enumerate}
\end{proposition}
\begin{proof}
\textit{Item~1} follows from~\eqref{p07:alg-J3}. \textit{Item~2} is obtained by passing to the upper limit in~\eqref{p07:alg-J8}. \textit{Items~3 and~4} are the reverse triangle inequality for norms and
the estimate of the length of the tail from the already proved Theorem~\ref{ltint:p07:asym-60}.
\end{proof}
On the whole catalog, the normalized summation
and the status checks of Theorem~\ref{p07:alg-J6} are applied. The uniformity
of the constants is required on the trajectory under consideration, and the expected risk refers to the same domain of observations as the cost contract.
A residual error does not exclude exact correspondence
of the discrete classes if its finite threshold is satisfied.
When all right-hand terms vanish and admissibility is preserved,
an asymptotic approximation of the joint probabilistic laws is obtained.
Summability of the squares of the right-hand terms gives summability of the corresponding defect.
Exact limiting physical correspondence requires the conditions stated above
for the existence and continuity of the limiting
representations and actual operations.
Neither monotonicity of each step nor the disappearance of all
alternative executions is assumed.
In the presence of jumps, their proved total tail is accounted for.
When the minimal sensitivity constants change,
formula~\eqref{p07:alg-J10} refers to a fixed upper estimate of the cost,
and not to an arbitrarily changing optimal cost.

\subsection{Main Theorem on the Accommodative Homomorphism}
\label{p07:main-accommodation}

Let us return to the argument with which the chapter begins: the conclusion of the first inference becomes in it a premise of the second. Having verified each inference separately, we do not yet know how they are connected in the computation of the transformer. For this we must trace what exactly is transmitted from one segment of the network to another and how the next segment uses the value received.

In the composition of two maps~\eqref{p07:two-maps}, the passage from an expression to a semantic unit preserves operations exactly. In the course of training the transformer, both the internal representations and the operators acting on them change. The main theorem establishes under what conditions training for next-token prediction leads to an asymptotically exact reproduction of the semantic operations of the language and of their compositions.

The subsection is organized as follows. Definition~\ref{ltint:p07:accommodation-data} collects the data of the theorem, and Definition~\ref{ltint:p07:accommodation-conditions} states four conditions on them. Theorem~\ref{ltint:p07:main-accommodation} asserts that under these conditions and a sufficient saving the composition is preserved under both passages. Lemmas~\ref{ltint:p07:economy-sufficient} and~\ref{ltint:p07:consistency-sufficient} give sufficient criteria for the conditions of the theorem, and Lemma~\ref{ltint:p07:eos-limit} shows when the homomorphism defect cannot tend to zero. At the end, the meaning of the estimate and the scope of its applicability are discussed.

The theorem compares the language and the trainable model on a set of checks chosen in advance. Therefore we first list what is fixed before training and which quantities are measured at each of its steps.

\begin{definition}[Data of the theorem on accommodation]
\label{ltint:p07:accommodation-data}
For the language of Chapter~\ref{sec:p01}, let the types of semantic units and the partial operations $\bar f$ on their values be given (Definition~\ref{ltint:p07:classes}). Consider the following objects:
\begin{itemize}
\item $\theta_t$~--- the trajectory of full gradient descent with step $\eta$ on the expected risk $R$ (Definitions~\ref{p04:o1} and~\ref{p04:o2});
\item $H$~--- the finite set of histories of a nonempty catalog of tests that is fixed before training (Definition~\ref{ltint:p07:catalog});
\item $\omega_{hj}=\mu_h\lambda_{hj}$~--- the positive weights of the tests of this catalog;
\item $D_t$~--- the homomorphism defect at step $t$ (Definition~\ref{ltint:p07:asym-score}), and $e_t(h)$~--- the mean squared discrepancy of the history $h$;
\item $G_t(h)$~--- the saving in executing the history $h$ (Definition~\ref{ltint:p07:asym-economy}).
\end{itemize}
As in Subsection~\ref{p07:directed-growth}, put
\[
 S_t=\sum_{h\in H}\mu_hG_t(h)e_t(h).
\]
The quantity $S_t$ is the error of the catalog at step $t$, weighted by the saving.

Three words are used to describe the checks.
\begin{itemize}
\item An \emph{act} of a history is the execution of one of its steps, that is, of one constructor, on the actually reached state.
\item A \emph{mandatory link} of a history is a formation, a reading, or a transfer of a representation without which the next act cannot be executed.
\item A \emph{route} at step $t$ is the set of discrete choices on which the vector of discrepancies depends: the route labels in the computation of the model (Definition~\ref{p03b:d-operator-contracts}) and the choices of segments and sites by rules given in advance. A training step on whose segment this set changes is called a step of \emph{change of route}.
\end{itemize}
\end{definition}

Three of the following four conditions concern the catalog of tests and the internal representations, and the fourth concerns the course of training. The first condition requires the catalog to check all declared operations. The second requires that each representation can be traced from its formation to its reading. The third requires the catalog to distinguish different semantic classes. The fourth connects the decrease of the risk with the decrease of the defect. The condition on the saving in execution is part of the theorem itself.

\begin{definition}[Conditions of accommodation]
\label{ltint:p07:accommodation-conditions}
We say that for the data of Definition~\ref{ltint:p07:accommodation-data} the \emph{conditions of accommodation} hold if the following four conditions hold.

\begin{enumerate}
\item \emph{Coverage of operations.}
\begin{itemize}
\item For each history $h\in H$, all its acts are verified on the actually reached states, including consistent mixed substitutions.
\item The catalog covers all declared constructors, admissible tuples of arguments and their representatives, as well as the cases of undefinedness. The reference representations of the arguments of each declared operation are among these representatives.
\item The semantic targets are given by the language. In the case of ambiguity, the joint law is verified with preservation of shared roles.
\end{itemize}

\item \emph{Traceability of representations.}
\begin{itemize}
\item The rules for choosing the actual segments $F_{t,f}$, the sites at which a representation is formed, and the ways of reading it are given before training. For each semantic class and each site, a rule for choosing the reference representation at step $t$ is given.
\item The origin of a representation, its actual use, and the admissibility of its transfer are verified by the criteria of Chapters~\ref{c5:chapter} and~\ref{sec:ltint-semantic-invariants}.
\item By the failure-label rule (Definition~\ref{ltint:p07:discrepancy}), the following are accounted for: the absence of a mandatory link, the impossibility of tracing a representation, the non-execution of the required reading or transfer, the inadmissibility of a substitution, and the violation of definiteness.
\item For each act, the formation of the representation of the result, its transmission to the ports of the receiving operator, and the preservation of the other necessary data are verified.
\item If a representation is verified by responses, then, as in Lemma~\ref{ltint:p07:g2-07}, it belongs to the admissible image. The catalog then includes probes of the actual and the reference representations at one reader with identical remaining live arguments and with one target signature. On this image, the distance between representations is bounded above by a function $\psi$ of the distance between their signatures, where $\psi$ does not depend on $t$, $\psi(0)=0$, and $\psi(r)\to0$ as $r\downarrow0$.
\end{itemize}

\item \emph{Separation of values.}
\begin{itemize}
\item For each pair of different classes of one type compared at one site, the catalog includes separating uses at a common receiving operator with identical other arguments. At one site, all classes that occur at it in the histories of the catalog are compared.
\item The distance between the target responses in these uses is bounded below by a positive constant.
\item On the compared states, the readers of these probes have a modulus of continuity common in $t$ with respect to the transmitted argument.
\end{itemize}

\item \emph{Consistency of training.}
\begin{itemize}
\item From some step $t_0$ on, at every step without a change of route the function $D=\|Y\|^2$ is differentiable on the segment of the step, and its gradient is Lipschitz on it with a common constant $M$.
\item At these same steps the gradients of the defect and of the risk are consistent:
\begin{equation}
 \langle\nabla D(\theta_t),\nabla R(\theta_t)\rangle
 \geq\chi S_t-\varepsilon_t,
 \qquad \chi>0,\quad \varepsilon_t\geq0,\quad
 \sum_t\varepsilon_t<\infty .
 \label{p07:training-consistency}
\end{equation}
\item At steps of change of route, if there are any, the estimate $D_{t+1}\leq D_t-\eta\chi S_t+j_t$ with $j_t\geq0$ and $\sum_tj_t<\infty$ is proved separately.
\item The conditions of Lemma~\ref{p04:o4} on the decrease of the risk hold.
\end{itemize}
\end{enumerate}
\end{definition}

Condition~\eqref{p07:training-consistency} means that a step of gradient descent on the risk reduces the defect to first order by at least $\eta\chi S_t$, less a summable correction $\eta\varepsilon_t$. Here $\chi$ is the consistency coefficient, and $\varepsilon_t$ is the violation of consistency admissible at step $t$. The condition refers only to the actually reached points $\theta_t$ and does not require estimates over all directions of the space of tests.

\begin{figure}[tbp]
\centering
\includegraphics[width=\textwidth]{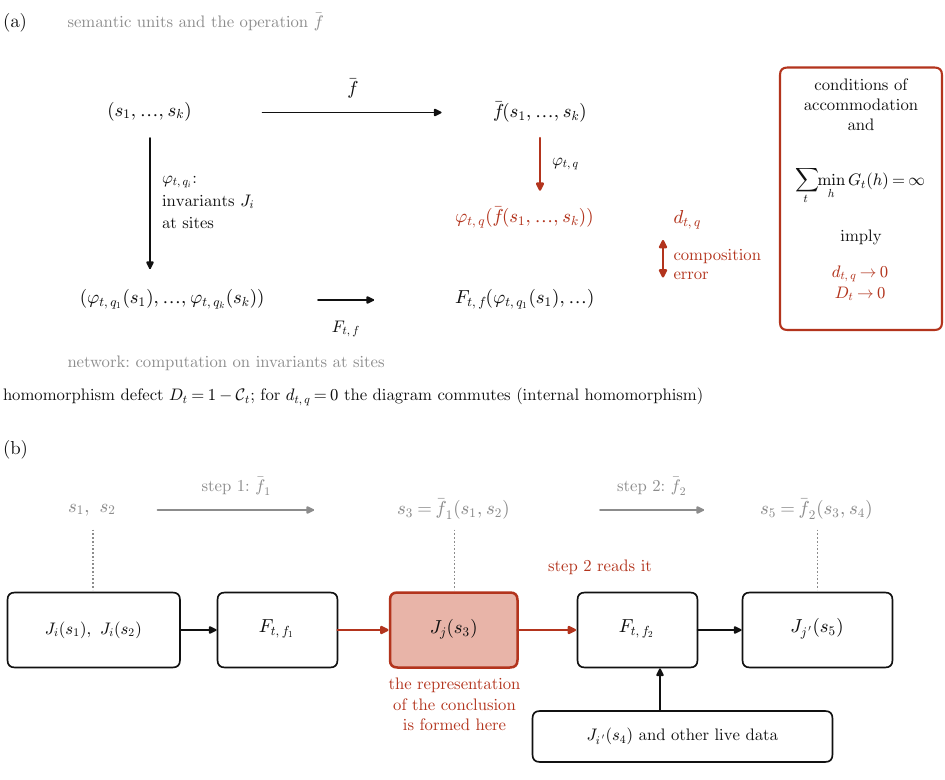}
\caption{The second homomorphism: semantic units and invariants of internal representations. (a)~The square: the operation $\bar f$ on semantic units and the computation $F_{t,f}$ on invariants at sites; the discrepancy between the two paths, measured by $d_{t,q}$, is the composition error. Under the conditions of accommodation and $\sum_t\min_h G_t(h)=\infty$ the composition error and the homomorphism defect $D_t$ tend to zero. (b)~Two steps of reasoning: the representation of the conclusion of the first step is formed at the output boundary and is read by the second step.}
\label{fig:homomorphism}
\end{figure}

The theorem adds to these conditions one requirement on the saving: the repeated use of ready values must remain profitable long enough for the sum of the saving over the training steps to be infinite. A diagram of the statement is shown in Fig.~\ref{fig:homomorphism}.

\begin{theorem}[Accommodative homomorphism]
\label{ltint:p07:main-accommodation}
Let the conditions of accommodation of Definition~\ref{ltint:p07:accommodation-conditions} hold and let the sum over the training steps of the saving that is minimal over histories be infinite:
\begin{equation}
 \sum_{t}\min_{h\in H}G_t(h)=\infty .
 \label{p07:economy-divergent}
\end{equation}
Then on the declared domain the composition is preserved under both passages~\eqref{p07:two-maps}, and the homomorphism defect tends to zero.

\begin{enumerate}
\item \emph{First passage.} The map $\bar d_q(x)=[d_q(x)]$ from the algebra of parses to the algebra of semantic classes is a homomorphism. For each admissible composition of expressions
\[
 \bar d_q(f_X(x_1,\ldots,x_k))=\bar f(s_1,\ldots,s_k),
 \qquad s_i=\bar d_{q_i}(x_i).
\]

\item \emph{Second passage.} The matchings $\varphi_{t,q}$ of semantic classes with their local invariant representations form an \emph{accommodative homomorphism} in the sense of Definition~\ref{ltint:p07:asym-limit}.
\begin{itemize}
\item For each defined operation and each of its uses on the indicated domain
\[
 \begin{aligned}
 d_{t,q}\bigl(&F_{t,f}(\varphi_{t,q_1}(s_1),\ldots,
                            \varphi_{t,q_k}(s_k)),\\
              &\varphi_{t,q}(\bar f(s_1,\ldots,s_k))\bigr)
                   \longrightarrow 0 .
 \end{aligned}
\]
The convergence is uniform over all acts of the finite catalog.
\item From some step on, all mandatory links are executed, and on undefined rows the prescribed value $\bot$ is reproduced.
\item The errors of joint probabilistic laws tend to zero.
\end{itemize}

\item \emph{Estimate of the defect.} Put $a=\eta\chi$ and
\[
 r_t=\eta\varepsilon_t+\frac{M\eta^2}{2}\|\nabla R(\theta_t)\|^2
\]
for the steps without a change of route, and $r_t=j_t$ for the steps of change of route. From the step $t_0$ on, the defect admits a nonincreasing upper bound $\widehat D_t$ tending to zero:
\[
 \widehat D_t=D_t+\sum_{k=t}^{\infty}r_k,\qquad
 \widehat D_{t+1}\leq\widehat D_t-a\sum_{h\in H}\mu_hG_t(h)e_t(h).
\]
\end{enumerate}
\end{theorem}

\begin{proof}
\textit{Item~1.} The contextual equivalence is compatible with the operations by Theorem~\ref{p01:t06}. Therefore the passage to classes gives the first equality by Proposition~\ref{ltint:p07:g2-01}. For the joint mass, Proposition~\ref{ltint:p07:g2-02} is applied. In particular, repeated use of one role preserves its value in each joint interpretation.

\textit{Item~3: inequality for one step.} Let $t\geq t_0$ and let the route not change at step $t$. The actual step equals $\theta_{t+1}-\theta_t=-\eta\nabla R(\theta_t)$. By the descent lemma for a function with a Lipschitz gradient
\[
 D_{t+1}\leq D_t-\eta\langle\nabla D(\theta_t),\nabla R(\theta_t)\rangle
 +\frac{M\eta^2}{2}\|\nabla R(\theta_t)\|^2 .
\]
Together with~\eqref{p07:training-consistency} this gives
\[
 D_{t+1}\leq D_t-aS_t+r_t .
\]
At steps of change of route the same inequality is part of condition~4 of Definition~\ref{ltint:p07:accommodation-conditions}. The series $\sum_tr_t$ converges: the series of $\varepsilon_t$ and $j_t$ converge by this condition, and $\sum_t\|\nabla R(\theta_t)\|^2<\infty$ by Lemma~\ref{p04:o4}. Thus the estimate~\eqref{p07:asym-directed} holds. Adding to both sides the remainder of the series $\sum_{k=t+1}^{\infty}r_k$, we obtain the stated inequality for $\widehat D_t$.

\textit{Item~3: convergence of the defect.} For $t\geq t_0$ the sequence $\widehat D_t$ is nonincreasing and nonnegative, hence convergent. The remainder of the series $\sum_{k\geq t}r_k$ tends to zero; consequently, the limit $D_\infty=\lim_tD_t\geq0$ exists. Summation of the inequality for $\widehat D_t$ gives
\[
 a\sum_{t=t_0}^{\infty}S_t\leq\widehat D_{t_0}<\infty .
\]
Put $G^{\min}_t=\min_{h\in H}G_t(h)$. Since $D_t=\sum_h\mu_he_t(h)$, we have $S_t\geq G^{\min}_tD_t$. If $D_\infty>0$ held, then from some step on $D_t\geq D_\infty/2$ would hold, and by~\eqref{p07:economy-divergent} the series $\sum_tG^{\min}_tD_t$ would diverge, contrary to the finiteness of $\sum_tS_t$. Consequently, $D_t\to0$, and together with it $\widehat D_t\to0$. This argument is a deterministic special case of the theorem of Robbins and Siegmund on almost supermartingales~\cite{pci-robbins1971siegmund}.

\textit{Item~2.} In a finite catalog all weights are positive, so from $D_t\to0$ it follows that the error of each act vanishes. In Appendix~\ref{p07:main-accommodation-estimates}, from this are derived the approach of the actual and the reference representations, the convergence of joint laws to the target ones, the vanishing of failures, and the preservation of the distinguishability of classes. In verifying each successive act, the representation actually obtained after the preceding acts and transfer is used. Successive application of the estimates to these representations gives~\eqref{p07:asym-hom} on all reached states of the declared history. Thus the requirements of Definition~\ref{ltint:p07:asym-limit} hold.
\end{proof}

\paragraph*{Condition on the saving.}
Condition~\eqref{p07:economy-divergent} concerns the sum of the saving over the whole of training. It is easier to verify a stronger property: from some step on, the saving of each history does not drop below a positive constant.

\begin{lemma}[Stably positive saving]
\label{ltint:p07:economy-sufficient}
Let the saving be stably positive, that is, $\liminf_{t\to\infty}G_t(h)>0$ for each history $h\in H$. Then the following statements hold.
\begin{enumerate}
\item There exist $t_1\geq t_0$ and $g_0>0$ such that $G_t(h)\geq g_0$ for all $t\geq t_1$ and $h\in H$. In particular, condition~\eqref{p07:economy-divergent} holds.
\item Under the conditions of accommodation, the defect is summable:
\[
 ag_0\sum_{t\geq t_1}D_t\leq\widehat D_{t_1}.
\]
\end{enumerate}
\end{lemma}
\begin{proof}
\textit{Item~1} follows from the finiteness of the set $H$. \textit{Item~2.} For $t\geq t_1$ we have $S_t\geq g_0D_t$. Summation of the inequality for $\widehat D_t$ from Theorem~\ref{ltint:p07:main-accommodation} from the step $t_1$ on gives the estimate.
\end{proof}

Condition~\eqref{p07:economy-divergent} is weaker than the condition of the lemma. It admits a decreasing saving, for example $\min_hG_t(h)\geq c/(t+1)$ with $c>0$, and steps with zero saving, provided the sum over the remaining steps is infinite. If the series~\eqref{p07:economy-divergent} converges, the theorem does not assert the convergence of the defect to zero.

\paragraph*{Sufficient criteria of the consistency of training.}
Condition~\eqref{p07:training-consistency} connects the gradients of the defect and of the risk directly. Subsection~\ref{p07:directed-growth} gives two conditions on the differentials of the tests and of the natural logits. Each of them, verified at $u=Y_t$, implies the consistency of training.

\begin{lemma}[Sufficient criteria of consistency]
\label{ltint:p07:consistency-sufficient}
In the notation of Theorem~\ref{ltint:p07:asym-62} and Proposition~\ref{ltint:p07:directed-contract}, the following statements hold.
\begin{enumerate}
\item Under the conditions of Theorem~\ref{ltint:p07:asym-62}
\[
 \langle\nabla D,\nabla R\rangle
 \geq(1-\rho)mS_t-\frac{b_t^2}{1-\rho},
\]
that is,~\eqref{p07:training-consistency} holds with $\chi=(1-\rho)m$ and $\varepsilon_t=b_t^2/(1-\rho)$.
\item Under the conditions of Proposition~\ref{ltint:p07:directed-contract}, \eqref{p07:training-consistency} holds with $\chi=cm$ and $\varepsilon_t=b_t^2/c$.
\item In both cases $\sum_tb_t^2<\infty$, and the quantities $a$ and $r_t$ of Theorem~\ref{ltint:p07:main-accommodation} coincide with~\eqref{p07:asym-remainder} and with the right-hand side of~\eqref{p07:rr-P}.
\end{enumerate}
\end{lemma}
\begin{proof}
\textit{Item~1} is obtained in the proof of Theorem~\ref{ltint:p07:asym-62}. \textit{Item~2.} For the directed contract, $\nabla D=2U^*Y$ and $\nabla R=CY+e$, hence
\[
 \begin{aligned}
 \langle\nabla D,\nabla R\rangle
 &=2\langle U^*Y,CY\rangle+2\langle U^*Y,e\rangle
 \geq2c\|U^*Y\|^2-2b_t\|U^*Y\|\\
 &\geq c\|U^*Y\|^2-\frac{b_t^2}{c}
 \geq cmS_t-\frac{b_t^2}{c}.
 \end{aligned}
\]
\textit{Item~3} is obtained by substituting the values of $\chi$ and $\varepsilon_t$ found above into the definitions of $a$ and $r_t$.
\end{proof}

The norm condition of Theorem~\ref{ltint:p07:asym-62} implies the directed one with $c=1-\rho$, so the second criterion is applicable more widely. For the binary softmax block of Subsection~\ref{p07:directed-growth}, the norm condition is violated, since the ratio of the norms equals $2/\lambda-1\geq3$, while the first inequality of the directed contract holds with $c=2/\lambda$.

\paragraph*{Meaning of the estimate.}
The quantity $\widehat D_t$ estimates the error taking into account the whole remaining course of training. Its computation requires an estimate of the tail of the series of losses $r_k$. It does not enter the objective function.

At an individual step the composition error may increase. The directedness of the change is expressed in the fact that the accumulated error, weighted by the saving from repeated use, is bounded:
\[
 a\sum_{t\geq t_0}S_t\leq\widehat D_{t_0}.
\]
Under condition~\eqref{p07:economy-divergent} it follows that each mandatory link is eventually reproduced with arbitrarily high accuracy.

\paragraph*{Scope of applicability.}
A positive saving by itself does not ensure agreement of gradients. In Proposition~\ref{ltint:p07:asym-64}, training leads to a local minimum with a nonzero transfer error, although reading the ready value is cheaper.

With partial coverage, Corollary~\ref{ltint:p07:asym-63} gives convergence for those histories on which the saving is stably positive. The remaining histories retain their weights in the total defect. The estimates of the acquisition cost from Theorem~\ref{ltint:p07:asym-60} and the probabilistic Corollary~\ref{ltint:p07:asym-61} make it possible to study a nonzero limiting error as well. Theorem~\ref{ltint:p07:g2-09} establishes the joint realizability of the operations of a finite semantic signature on a bounded horizon. The realization bridge of Theorem~\ref{ltint:p00:src:a11:thm:bridge} describes the class of causal architectures that admit such componentwise computations.

The required resource depends on the complexity of the semantic operations of the language. Three results of Chapter~\ref{c5:chapter} characterize the resource and training prerequisites of the class under consideration.
\begin{itemize}
\item By Proposition~\ref{c5:alg-C7}, the number of independently controllable corrections does not exceed the dimension of the space of parameter changes that preserve the already learned functions to first order.
\item Proposition~\ref{c5:t166} indicates a sufficient reserve of coordinates for writing new values without violating the earlier linear readings.
\item Theorem~\ref{c5:rr-H} relates the accessibility of corrections and the conditioning of training to the convergence of the error on the semantic sample even with a nonzero common excess risk.
\end{itemize}
The conditions of the main theorem are retained. A more detailed quantitative theory of the dependence on the capacity of the architecture and the complexity of the language lies beyond the scope of this work.

In Theorem~\ref{p07:alg-A10}, an entire functional ensemble may serve as the carrier of an action. Under its conditions, the same action on semantic classes admits different physical realizations. Conditions of accuracy on discrete classes at nonzero error of probabilistic observations are given by Theorem~\ref{p07:alg-J6}.

\paragraph*{Coverage and the limit of training.}
The probabilistic Corollary~\ref{ltint:p07:asym-61} estimates the probability of improvement relative to the start under a prespecified law of starts. In Theorem~\ref{ltint:p07:main-accommodation}, the accuracy of operations is considered along one trajectory on a fixed catalog. Full coverage of the declared operations is specified by this catalog.

The possibility of exactly reproducing the probabilistic targets of the catalog requires a separate check. The following lemma gives a case in which it is absent. The language requires in it stopping with probability one, while the softmax output with finite logits leaves a positive probability to the other allowed tokens.

\begin{lemma}[Target concentrated on the stop symbol]
\label{ltint:p07:eos-limit}
Let the catalog include a test of weight $\omega>0$ with a target law concentrated on EOS. Let the output mask be fixed and admit at least one more token, and let the logits converge to finite values. Denote by $q_{\infty,\mathrm{EOS}}$ the limiting probability of the symbol EOS. Then $q_{\infty,\mathrm{EOS}}<1$ and
\[
 \liminf_{t\to\infty}D_t
 \geq \frac{\omega}{2}(1-q_{\infty,\mathrm{EOS}})^2>0 .
\]
\end{lemma}
\begin{proof}
At finite logits, softmax gives each allowed token a positive probability, hence $q_{\infty,\mathrm{EOS}}<1$. The squared norm of the discrepancy vector of a probabilistic test equals half the squared Euclidean distance between the laws (Subsection~\ref{p07:asymptotic}). It is not less than half the squared difference of the probabilities of the symbol EOS. Multiplication by the weight $\omega$ and passage to the limit give the estimate.
\end{proof}

Therefore convergence of the defect to zero in this case excludes a finite limit of the logits under such a mask. If the mask leaves only EOS, the pointwise law is attainable already at finite logits.

\paragraph*{Limiting network.}
Theorem~\ref{ltint:p07:main-accommodation} describes a sequence of models along the training trajectory. An exact correspondence for a single limiting model requires additional conditions, listed in Remark~\ref{ltint:p07:limit-config}. Let, under the conditions of Subsection~\ref{p07:asymptotic}, an admissible limiting configuration exist, and let the operations and extractions be continuous in passing to it. Let the domain, the distinguishability of classes, and the physical conditions of reading and transfer also be preserved. Then the limiting equality gives the exact internal homomorphism~\eqref{p07:internal-eq} by Theorem~\ref{ltint:p07:g2-06}. From the convergence of $D_t$ to zero alone, neither the convergence of parameters nor the existence of a perfectly trained transformer follows.

In the example with two inferences, the network forms a representation of the conclusion of the first inference and uses it as a premise of the second. Under the conditions of the main theorem, this connection becomes asymptotically exact, although the representations themselves and the ways of transforming them may continue to change.

\clearpage
\phantomsection
\addcontentsline{toc}{section}{Conclusion}
\section*{Conclusion}

This work establishes under what conditions semantic actions and their
compositions acquire a correspondence in the actual computations of a
transformer. The strength of this approach is that
semantic distinctions are specified independently of the model, and the correspondence is
verified through reading, formation, and the actual transfer of values,
and not through the accuracy of the external prediction or the presence of a decoder. The main
theorem relates such a correspondence to the ordinary objective function of
next-token prediction under full gradient descent on the
expected risk. The conclusion of asymptotic exactness refers to
a finite, previously fixed catalog with positive weights,
provided that all the conditions of the theorem hold, including the consistency of
training, an infinite sum of the saving over the training steps, coverage,
and the distinguishability conditions.
Saving alone is not sufficient, as the counterexample presented shows.
Whether these conditions are satisfiable for specific trained
models, and the extension of the catalog beyond the established domain,
remain separate research problems.

Knowing the meaning of a linguistic expression, we can look for its carrier
in the computations of a transformer. It is natural to pose the converse problem as well.
Can one, from the internal invariants of a transformer and the operations on them,
determine what knowledge the model has acquired and how this knowledge is organized?

Suppose that from several facts stated in a text the model
has drawn a conclusion that is nowhere formulated in the text itself.
What premises did it extract from what it read? What knowledge,
acquired in the course of training, did it use to connect
these premises with one another? How did the new judgment arise, and how did it
itself become a premise of further reasoning?

To answer these questions, it will be necessary to trace how one
and the same knowledge manifests itself in the computations when processing different
texts. It remains to determine to what extent the totality of such
observations makes it possible to recover the relations formed in the course of training.
In this we see one of the initial problems of a mathematical theory of the
representation, organization, and transformation of knowledge in neural
models.

For the study of the internal structure of a transformer, the possibility of
predicting properties of the computation from the regularities of language is especially
important. Suppose, for example, that one statement
can be reached in two different ways. If on the domain under consideration
the conditions of the internal homomorphism theorem hold, then in any
admissible continuation on this cover, a consistent replacement of one
record of the statement by another preserves the meaning of the inference. The verification requires
compatible substitutions, an actual transfer to the recipient, and preservation of the
remaining live arguments. The method of substituting intermediate
representations provides the corresponding trial~\cite{p03b-geiger2025}.
Applying the conclusion to new continuations requires verifying that
their reached states belong to the domain under consideration.

If a violation of this regularity can be localized, it will be possible
to distinguish the causes of errors of a transformer. One and the same
erroneous answer may arise for different reasons. The network may have
lost an essential distinction between premises already when reading
the text. It may also have preserved this distinction but, in the inference,
used a different premise. Having established where and how the
semantic link was broken, one can pose the problem of a targeted correction
of the error while preserving the other functions in which
the same parts of the network participate.

The semantic structure of language also gives a common basis for comparing
models of different architectures. If two models, under the conditions of
Theorem~\ref{p07:alg-A10}, exactly reproduce all the operations of one
and the same algebra of semantic actions and their compositions, then through the language
one can establish an isomorphism between the algebras of actions of functional
ensembles of these models on the corresponding classes of states.
Such a comparison is carried out by the domains of definition
and the results of the actions on common semantic classes. In each
model, these actions have their own physical realizations.
In connection with the hypothesis of convergence of representations
in different neural networks~\cite{ltint-huh2024}, it is especially interesting
to determine how close these algebras are for models that have attained different
degrees of mastery of language. Which features of the internal organization of models
are predetermined by the language itself, and which depend on the architecture and the history
of training of each of them?

For cognitive science, one of the central questions is
how the ability to understand new combinations of familiar
elements arises~\cite{ltint-fodor1988,ltint-lake2023}. The study of the
accommodation of a transformer makes it possible to relate this question to the economics of
learning. One and the same content may occur thousands of times
as part of a few stable expressions or equally often enter
into a multitude of different semantic constructions. What diversity of
uses ensures, for a given architecture, a stable
advantage of a general method of recognition? To what extent does this
advantage explain the ability of a network to apply learned
operations in combinations it has not encountered before?

The three classifications of invariants may become the basis of a quantitative
study of the computational capabilities of a transformer. How many
distinct semantic invariants take part in the processing of a specific
text? How many of them must be preserved simultaneously at each
step of the computation? For such a count, it will be necessary to distinguish the formation
of a new invariant from the transfer or repeated computation of an already
obtained value and to take into account the possibility of several physical
realizations of one invariant. For example, for counting actions one can
identify realizations with the same domain of definition
and the same results on common semantic classes in a given
system of continuations. Counting physical carriers will require distinguishing
places and groups of ports. If one establishes which semantic distinctions can
change independently and must remain accessible to subsequent
operations, it will be possible to estimate from below the volume of resources needed
to solve entire classes of problems.

Finally, the very question of how the structure of the subject of learning
is reproduced in the internal organization of the learning system
goes beyond the theory of language. It can also be posed in the study of
visual perception and in the investigation of how a system
masters spatial relations and the regularities of the physical
world. In each of these areas, it will be necessary to describe, independently of the model,
how a whole is formed from parts and what is preserved under its
transformations. By comparing these regularities with those that
take shape in the system itself in the course of training, it will be possible to determine
to what extent the accommodative homomorphism expresses a general principle
of the formation of internal representations.

\phantomsection
\addcontentsline{toc}{section}{Acknowledgements}
\section*{Acknowledgements}
\subsection*{Author contribution and use of artificial intelligence}

\paragraph{Authorship.}
The paper has a single author. The language models used in the work
are not coauthors: they cannot be held responsible for the content of the work
and do not meet the authorship criteria of the International Committee of Medical
Journal Editors.

\paragraph{Role of the author.}
The idea of the study, the formulation of the problem, and the initial intuitive
ideas underlying the theory belong to the author. The general scheme of the theory
also belongs to the author: the language, the semantic units that a transformer forms
and reuses in its internal states, and the invariant
structures of these states, connected by two homomorphisms. The author directed
the study: chose the directions, decided which results would enter
the paper, set the requirements on the generality and rigor of the statements and on the clarity
of the exposition, required formal verification in the Lean system, and approved the
final text.

\paragraph{Role of the language models.}
The study was conducted as a prolonged scientific dialogue between the author and two
language models: ChatGPT (OpenAI) and Claude (Anthropic). The author
regards the models as research instruments: the model proposes,
and the decision on the direction of the work and on what to count as a result
is made by the human. The models proposed definitions, formulations of theorems,
proofs, and counterexamples. They searched for and analyzed the scientific literature,
wrote the formalization code in Lean~4, wrote the text of the paper in Russian,
translated it into English, and checked each other's work. The figures
were produced by Python programs written by the models; image generators
were not used.

\paragraph{Verification of the results.}
The reliability of the results does not rest on the authority of a model. The results
of the paper are formalized in Lean~4 with the Mathlib library and verified by the compiler:
of the 420 theorems, propositions, lemmas, and corollaries, 393 are formally proved.
Of the others, 23 belong to known mathematics and 4 are numerical examples;
they are proved in the paper. The formalization uses no axioms other than the standard
\texttt{propext}, \texttt{Classical.choice}, and \texttt{Quot.sound}, and contains no
unfinished proofs. Several published results of other authors that are absent from
Mathlib enter the formal statements as explicit hypotheses.
Each formalized statement in the text carries a reference to its code.
The proofs given in the paper and in the appendices have passed independent checks
in which one model checked the work of the other.

\paragraph{The author's understanding of the content of the work.}
The author understands the idea of the work, its definitions, the formulations of the main theorems,
and the general course of the proofs. The details of some of the proofs, above all the long
computations of the appendices, the author did not verify personally. For them the author relies on
verification in Lean where it exists and on the cross-checks by the models.

\paragraph{Responsibility.}
The author has sufficient grounds to consider the work correct and bears full
responsibility for its content, the correctness of the proofs, and the reliability of the
results.

\phantomsection
\addcontentsline{toc}{section}{Funding}
\section*{Funding}
The study was self-funded by the author.
No external funding was received.

\phantomsection
\addcontentsline{toc}{section}{Conflict of interest}
\section*{Conflict of interest}
The author of this article declares no financial conflict of interest
with the content of this article. There are no other conflicts of interest.

\phantomsection
\addcontentsline{toc}{section}{Availability of data, code, and supplementary materials}
\section*{Availability of data, code, and supplementary materials}
The present study is theoretical. No empirical data
were used. The mathematical constructions and proofs
are presented in the manuscript and its appendices.
The Lean~4 formalization that accompanies this paper is available at
\url{https://github.com/kutomanovhennadii/transformer-semantic-structure}.
Its README maps every numbered statement of the paper to its Lean
declarations or says that the statement is not formalized. The axiom report in the
same repository lists the axioms on which each theorem depends.
All versions of the repository are archived at Zenodo:
\url{https://doi.org/10.5281/zenodo.25426083}.

\clearpage
\appendix
\section{Proofs of the Constructive Results of the Abstract Model}
\label{ltint:p00:app}

\subsection{Finite Interpolation}
\label{ltint:p00:app:interpolation}

We prove Theorem~\ref{ltint:p00:f16}. First we estimate the accumulation of the local error in a single working representation, and then we construct a finite separating code and an interpolating update.

\begin{lemma}[Uniform composition]
\label{ltint:p00:src:a11:lem:composition}
Let the reference operations $P_1,\ldots,P_L$ have Lipschitz constants $K_\ell$ in the indicated norm on the cube of radius $R$. The reference trajectories lie in the cube of radius $R_0<R$. Denote by $E_\ell$ the error after $\ell$ operations, that is, the distance in the norm $\|\cdot\|_{\max}$ between the decoded actual and the reference working states. Let the initial error satisfy $E_0\le e_0$, and let the realized operations satisfy the local estimate C3 with error $\delta$. We introduce
\begin{align*}
 A_0&=1,& A_\ell&=K_\ell A_{\ell-1} &&\text{--- multiplier of the initial error $e_0$},\\
 B_0&=0,& B_\ell&=1+K_\ell B_{\ell-1} &&\text{--- multiplier of the local error $\delta$}.
\end{align*}
If $\delta B_\ell+e_0 A_\ell<R-R_0$ for all $\ell=0,\ldots,L$, then
\[
 E_\ell\le\delta B_\ell+e_0 A_\ell .
\]
All constants are independent of the length, provided that the $K_\ell$ are independent of it.
\end{lemma}
\begin{proof}
For the actual working state $v$ and the reference state $u$ before the operation $\ell$ we have
\[
 \|G_\ell(v)-P_\ell(u)\|
 \le\|G_\ell(v)-P_\ell(v)\|+\|P_\ell(v)-P_\ell(u)\|
 \le\delta+K_\ell E_{\ell-1}.
\]
Here $G_\ell$ is the decoded realized operation. Induction gives the stated estimate and, simultaneously, the membership of the actual trajectory in the cube on which C3 is applied. In particular, for an exact initialization
\[
 B_\ell=\sum_{j=1}^{\ell}\prod_{r=j+1}^{\ell}K_r.
\]
For finite $L$ the choice of a sufficiently small $\delta$ ensures an arbitrarily small final error uniformly over the lengths.
\end{proof}

\subsubsection{Separating Code of Finite Prefixes}
\label{ltint:p00:src:a11:code}

Constructions with causal means, an initial symbol, and normalized counters are known~\cite[Sections 3.4, 3.5.1, 5.1.2]{p00-yang2025cookbook}\cite[Lemma 5.4, Theorem 5.7]{p00-yang2024counting}. In a problem with a finite set of exceptions it suffices to single out those positions at which the given prefixes are compared. The code must preserve this distinction as the full length of the word increases.

Let $q=|\mathcal A|$ and $k\ge1$. The first operation C1 writes the mean of the BOS indicator (see also Proposition~\ref{ltint:p00:bos}):
\[
 \nu_i=\frac{1}{i+1}.
\]
For $1\le j\le k$ and $a\in\mathcal A$ we introduce
\begin{align*}
 \sigma_j&=\frac{1}{(j+1)(j+2)} &&\text{--- radius of the selector},\\
 c_j&=2+\nu_j &&\text{--- center of the selector},\\
 x_{i,a}&=\nu_i+2t_{i,a} &&\text{--- argument of the selector}.
\end{align*}
Here $t_{i,a}$ equals one if the token of position $i$ equals $a$, and zero otherwise.

\begin{lemma}[Finite position-token selectors]
\label{ltint:p00:src:a11:lem:selectors}
The local functions
\[
 H_{j,a}(u_i)=
 \frac{(x_{i,a}-c_j+\sigma_j)_+-2(x_{i,a}-c_j)_+
 +(x_{i,a}-c_j-\sigma_j)_+}{\sigma_j}
\]
equal $\mathbf1_{\{i=j,\ a_i=a\}}$ on the reference input. All of them are computed by a single operation C2 with $3kq$ scalar elements.
\end{lemma}
\begin{proof}
The triangular function equals one at the center $c_j$ and zero outside the interval of radius $\sigma_j$. For $a_i=a$ the center is attained only at position $j$. For $i>j$ the difference $\nu_j-\nu_i$ is not less than $\nu_j-\nu_{j+1}=\sigma_j$; for $i<j$ the difference $\nu_i-\nu_j$ is not less than $\nu_{j-1}-\nu_j>\sigma_j$. For another token $x_{i,a}\le1$, whereas $c_j>2$, so the function is also zero. All the forms are affine in the already available coordinates and are combined in a single local update.
\end{proof}

After the positions have been singled out, the information about them is still distributed over the prefix. The next mean combines it in the representation of the last position. For a word $w=(a_1,\ldots,a_m)$ we obtain
\begin{equation}
 b_{j,a}(w)=\frac{1}{m+1}\sum_{i=0}^{m}H_{j,a}(u_i)
 =\frac{\mathbf1_{\{j\le m,\ a_j=a\}}}{m+1}.
 \label{ltint:p00:src:a11:eq:code}
\end{equation}
The vector $b(w)$ has $kq$ coordinates. The formula also applies for $m>k$.

\begin{lemma}[Separation of a finite domain]
\label{ltint:p00:src:a11:lem:separation}
For distinct words $w,w'$ of length at most $k$
\[
 \|b(w)-b(w')\|_\infty\ge\frac1{k+1}.
\]
In particular, the code is injective. If each code is computed with an error of at most $\xi<1/(2(k+1))$, the computed vectors are also distinct.
\end{lemma}
\begin{proof}
If the lengths differ, there is a row of the code that is nonzero only for the longer word. If the lengths are equal, there is a position with a different token, and the corresponding coordinate is positive for only one word. The positive value is not less than $1/(k+1)$. For approximate codes, the two deviations reduce the gap by at most $2\xi$.
\end{proof}

\begin{lemma}[Scalar separation of a finite set]
\label{ltint:p00:src:a11:lem:projection}
Let $P$ consist of $r$ distinct words of length at most $k$, and let $p=kq$. There exists an integer $t$ in the range from $0$ to $(p-1)r(r-1)/2$ inclusive for which the linear form
\[
 \ell(b)=\sum_{h=0}^{p-1}t^h b_h
\]
is injective on the codes of $P$ (for $h=0$ the coefficient equals one).
\end{lemma}
\begin{proof}
For each pair of distinct codes, equality of the values means that $t$ is a root of a nonzero polynomial of degree at most $p-1$. In total there are at most $(p-1)r(r-1)/2$ forbidden values. In the indicated integer range there is one more value. For $r\le1$ there is no need to distinguish pairs.
\end{proof}

If $|P|\ge2$, denote by $\Delta>0$ the minimal gap between the distinct scalar codes of $P$, and by $\|\ell\|_1$ the sum of the absolute values of the coefficients of the linear form. For an error of the vector code of at most $\xi$ it suffices that $2\xi\|\ell\|_1<\Delta$. For $|P|\le1$ no separation is required. This condition is not a statement about the uniform separation of all words by a single scalar code.

\subsubsection{Interpolating Update}
\label{ltint:p00:src:a11:interpolation}

Distinguishable representations of prefixes allow different outputs to be assigned to them by one local transformation. In finite interpolation this reduces the problem to matching values on a finite set of codes. Finite interpolation by transformers has been studied, in particular, in~\cite[Theorems 17, 20, 21]{p00-madden2025next}\cite[Theorem 4.1]{p00-yu2025memorization}. In the next-token setting with permutation-invariant aggregation and a fixed input length, Kajitsuka and Sato~\cite[Theorem 4.1]{p00-kajitsuka2025optimal} construct memorization of $N$ sequences with $\tilde O(\sqrt N)$ parameters; there too a finite set of sequences is mapped to scalar identifiers~\cite[Definition 4.1]{p00-kajitsuka2025optimal}. Here a sufficient chain of the component operations of Definition~\ref{ltint:p00:src:a11:def:components} is constructed for prefixes of different lengths, without any assumption of injectivity of the whole network. The width $|P|$ of the last local update makes no claim to optimality.

Proof of Theorem~\ref{ltint:p00:f16} for a finite table.
\begin{proof}
An empty table imposes no constraints. For a nonempty table set $k=\max_{w\in P}|w|$ and use the code and the linear form of the preceding subsection. We order the $r=|P|$ distinct scalar codes:
\[
 x_1<\cdots<x_r,\qquad v_j=v(w_j),\qquad x_j=\ell(b(w_j)).
\]
For $r\ge2$ set
\[
 d_j=\frac{v_{j+1}-v_j}{x_{j+1}-x_j},\qquad 1\le j<r.
\]
The vector piecewise affine function
\[
 V(x)=v_1+d_1(x-x_1)_+
 +\sum_{j=2}^{r-1}(d_j-d_{j-1})(x-x_j)_+
\]
has the value $v_1$ at $x_1$ and the slope $d_j$ on each interval $[x_j,x_{j+1}]$. Consequently $V(x_j)=v_j$ for all $j$. For $r=1$ the constant $v_1$ is used.

The function $V(\ell(b))$ is realized by the fourth operation C2 with $r$ scalar elements, including the constant. The previous three operations construct the code. All coefficients are finite, the reference trajectories are bounded on the required domain; in particular, the range of $\ell$ is bounded on the cube of codes, and the spline is continuous. The Lipschitz constants are finite. Lemma~\ref{ltint:p00:src:a11:lem:composition} and the strong readout give an arbitrary common numerical accuracy. For a strict selection it suffices to take $v(w)=e_{f(w)}$, where $e_y$ is the unit vector of the output coordinate $y$. The reference margin equals one and is preserved by the estimate after Lemma~\ref{ltint:p00:src:a11:lem:composition}.
\end{proof}

For a finite domain a maximal context length $C\ge k+1$ suffices. The exact result refers to the reference program; for an actual profile, numerical approximation or an exact discrete solution is proved. Exact realization of arbitrary real logits by an actual profile, or a prescribed behavior outside $P$, is not claimed.

\subsection{Modern Profile}
\label{ltint:p00:app:realization}

We prove Theorem~\ref{ltint:p00:src:a11:thm:bridge}. The notation of Subsection~\ref{ltint:p00:realization-profile} is used; $D$ is the number of working coordinates, and $R$ is the radius of the bounded cube from the conditions C3 and C4, and not the notation for the readout from the preceding chapters.

\begin{proof}
Let $d=D+1$ and $0<s\le1$. The working state is represented by the physical vector
\[
 I_s(u)=(1,su).
\]
The first coordinate is preserved by all residual updates. We choose unit RMSNorm coefficients and zero biases, and set
\begin{align*}
 \chi_s(u)&=\sqrt{\varepsilon+(1+s^2\|u\|_2^2)/d} &&\text{--- the denominator of RMSNorm on the vector $I_s(u)$},\\
 \chi_0&=\sqrt{\varepsilon+1/d} &&\text{--- its value at $u=0$},\\
 \zeta_s(u)&=\chi_0/\chi_s(u) &&\text{--- the normalization multiplier}.
\end{align*}
After the normalization and the linear restoration of the scale we obtain $\zeta_s(u)(1,u)$. For $\|u\|_\infty\le R$
\[
 0<\zeta_s(u)\le1,\qquad
 1-\zeta_s(u)\le C_Rs^2,\qquad
 C_R=\frac{DR^2}{d\chi_0^2}.
\]
The estimate follows by rationalizing the difference of the roots. Therefore any affine form $h(u)$ can be read out by a linear form of the normalized state as $\zeta_s(u)h(u)$, using the constant coordinate.

\paragraph{The mean.}
In the attention head we set $Q=K=0$, and the positional corrections and biases are zero. RoPE preserves zeros; the weights at the admissible positions are exactly $1/(i+1)$. The value projection computes $\zeta_s(u)V(u)$, and the output projection writes the $s$-fold update only to the selected working coordinates. After the inverse readout the error of the mean is not greater than
\[
 C_Rs^2\sup_{\|u\|_\infty\le R}\|V(u)\|_\infty.
\]
The constant does not depend on the number of summands. The unused fully connected part of the block has a zero output projection.

\paragraph{Local operations.}
For $t\ge1$ we define
\[
 \psi_t(x)=\frac{\operatorname{SiLU}(tx)}{t},\qquad
 \operatorname{SiLU}(x)=\frac{x}{1+\exp(-x)}.
\]
For all $x$ we have
\[
 |\psi_t(x)-x_+|=\frac{|x|}{1+\exp(t|x|)}\le1/t.
\]
For each $h_j$ the first branch of SwiGLU receives $t\zeta_sh_j(u)$, and the second receives $\zeta_s$ from the constant coordinate. The output coefficients equal $sc_j/t$. Therefore in the working coordinates the actual update equals
\[
 \sum_j c_j\zeta_s(u)\psi_t(\zeta_s(u)h_j(u)).
\]
The positive part is homogeneous for a positive scale. The error of each summand does not exceed
\[
 \|c_j\|_\infty\left(\frac1t+2C_Rs^2
               \sup_{\|u\|_\infty\le R}|h_j(u)|\right).
\]
The unused attention branch has a zero output projection. The preservation of the first coordinate and of the untouched working coordinates is ensured by the residual connections. The same $I_s$ is used for all blocks. The choice $t=s^{-1}$ for sufficiently small $s$ gives any required local accuracy; Lemma~\ref{ltint:p00:src:a11:lem:composition} transfers it to the whole program.

\paragraph{The readout.}
The final RMSNorm and an independent linear projection with the coefficient $\chi_0/s$ give
\[
 z_y=\zeta_s(u)u_y,\qquad
 \lambda_*=\frac{\chi_0}{\sqrt{\chi_0^2+s^2DR^2/d}}>0.
\]
On the same cube $|z_y-u_y|\le C_Rs^2R$. Thus a single choice of $s$ ensures both the local and the output accuracy. Multiplying all output scores by a common positive coefficient preserves a strict selection; this conclusion does not carry over automatically to tied input and output matrices.

\paragraph{Smoothness and consistency.}
For a fixed context length the normalization is smooth because $\varepsilon>0$, the denominator of the softmax is positive, and SiLU is smooth. Composing these maps with affine operations and the product of branches gives joint smoothness in the states and the parameters, including the parameters of the queries and keys. For unit RMSNorm coefficients and $\chi=\sqrt{\varepsilon+\|x\|_2^2/d}$ its derivative equals
\[
 DN(x)=I/\chi-xx^{\mathsf T}/(d\chi^3),
 \qquad \|DN(x)\|_2\le\varepsilon^{-1/2}.
\]
The eigenvalues transverse to $x$ equal $1/\chi$, and along $x$ equal $\varepsilon/\chi^3$. Local maps with finite weights have bounded derivatives on bounded cubes. For a fixed profile and finite parameters, the uniform boundedness of the states over the length for bounded inputs follows by induction: the local maps are bounded on a bounded input, the mean preserves the bound on the values, and the number of residual updates is finite. In the constructed witness the attention weights do not depend on the input states; on bounded cubes the composition has finite Lipschitz constants in the norm $\|\cdot\|_{\max}$ that are independent of the length, since the mean has norm at most one and the local operators act by positions. The local maps, values, and readout are the same at all positions. The full mask and a fixed positional rule ensure prefix consistency of all restrictions. Consequently, the profile is positionally homogeneous (the local interfaces do not depend on the position number, except for the declared causal mask and the relative positional action) and admits the indicated extension. The homogeneity property of the local interfaces also applies to raw homogeneous inputs without BOS; the unique BOS is a condition of a particular task, and not an absolute positional embedding.
\end{proof}

\subsection{Auxiliary Proofs of Operator and Probabilistic Results}
\label{ltint:p00:app:aux}

\paragraph{To Statement~\ref{ltint:p00:src:a08:prop:rms}.}\label{ltint:p00:src:a08:prop:rms:proof}
\begin{proof}
For $\varepsilon>0$, differentiation at zero gives $C=C'$, since $Dn_\varepsilon(0)=\varepsilon^{-1/2}I$. Cancelling the nonzero vector $Cx$ gives $\|Cx\|=\|x\|$ for all $x\ne0$, that is, orthogonality. For $\varepsilon=0$ the map $(C')^{-1}C$ sends every nonzero $x$ to a positive scalar multiple of $x$. Linearity, applied to the basis vectors and their pairwise sums, gives one common positive multiplier $\lambda$ (for $d=1$ the statement is immediate). Substitution gives $\|C'x\|=\|x\|$. The converse statements are verified directly.
\end{proof}

\paragraph{To Statement~\ref{ltint:p00:src:a08:prop:ln}.}\label{ltint:p00:src:a08:prop:ln:proof}
\begin{proof}
For positive $\varepsilon$ the derivative at zero gives $PC=C'P$. This equality implies that $L$ is preserved by the map $C$ and $E$ by the map $C'$. Cancelling the nonzero numerator gives the preservation of the norm on $E$; conversely, substitution suffices. For zero $\varepsilon$ the preservation of the domain implies $C(L)=L$, and the image of the normalized vectors generates $E$, whence $C'(E)=E$. On $E$ we apply the preceding criterion to $PC|_E$ and $C'|_E$ with the same denominator $\sqrt{\|x\|^2/d}$. The converse follows by decomposing $x$ into the components in $E$ and $L$.
\end{proof}

\paragraph{To Statement~\ref{ltint:p00:src:a01:thm:causal-jacobian}.}\label{ltint:p00:src:a01:thm:causal-jacobian:proof}
\begin{proof}
For $j\notin\mathcal J(i)$ and $v\in E_j$ the curve $t\mapsto(x+t\iota_jv,\theta)$ remains in $U$ in a neighborhood of zero and preserves $P_i$. The output $\pi_iF$ is constant on it. Its derivative at zero equals $J_{ij}v$, whence~\eqref{ltint:p00:src:a01:eq:forbidden-zero}.

The coordinate projection $P_i$ is open. In a neighborhood of each point of its image a local section with the remaining coordinates fixed is chosen, lying in $U$. On such a neighborhood $f_i$ equals the composition of $\pi_iF$ with this affine section. Hence $f_i$ is of class $C^1$, and the formula for the derivative follows from the chain rule.

For the converse inference we restrict $\pi_iF$ to the section with fixed $P_i$. The derivative of the restriction with respect to all free coordinates is zero. On an open section this implies local constancy, and connectedness implies constancy on the whole section. We apply Proposition~\ref{ltint:p00:f02}.
\end{proof}

\paragraph{To Statement~\ref{ltint:p00:src:a01:prop:jacobian-paths}.}\label{ltint:p00:src:a01:prop:jacobian-paths:proof}
\begin{proof}
We successively apply the formula for block multiplication; all products have consistent types of the intermediate spaces. By~\eqref{ltint:p00:src:a01:eq:forbidden-zero} a forbidden edge annihilates the corresponding summand.
\end{proof}

\paragraph{To Statement~\ref{ltint:p00:src:a06:thm:mobius}.}\label{ltint:p00:src:a06:thm:mobius:proof}
\begin{proof}
Substituting~\eqref{ltint:p00:src:a06:eq:mobius} into the right-hand side of~\eqref{ltint:p00:src:a06:eq:reconstruction} and interchanging the finite sums gives
\[
 \sum_{T\subseteq S}\mu(T)
 =\sum_{U\subseteq S}f(U)
       \sum_{U\subseteq T\subseteq S}(-1)^{|T\setminus U|},
\]
where the inner sum equals $(1-1)^{|S\setminus U|}$, that is, one for $U=S$ and zero otherwise. Uniqueness follows by induction on $|S|$ from the equality $\mu(S)=f(S)-\sum_{T\subsetneq S}\mu(T)$. The formulas of orders zero, one, and two are obtained by substitution. If $\mu(T)=0$ for $|T|\ge2$, the reconstruction gives the additive form. Conversely, for the additive form the family with zero terms of order at least two recovers $f$ and by uniqueness coincides with~\eqref{ltint:p00:src:a06:eq:mobius}.
\end{proof}

\paragraph{To Statement~\ref{ltint:p00:src:a09:thm:mincard}.}\label{ltint:p00:src:a09:thm:mincard:proof}
\begin{proof}
By the two conditions of the theorem, $S$ satisfies the predicate if and only if $\pi_*S$ satisfies the corresponding predicate. The inverse map is induced by $\pi^{-1}$. A bijection preserves the cardinality of each set, as well as the inclusion relation in both directions. Hence follow the equality of the sets of cardinalities, the equality of the minima with the convention~\eqref{ltint:p00:src:a09:eq:mincard}, and the correspondence of both minimalities. The restriction of the bijection to families of fixed cardinality gives the equality of their numbers.
\end{proof}

\paragraph{To Statement~\ref{ltint:p00:f14}.}\label{ltint:p00:f14:proof}
\begin{proof}
The normalization of a finite product follows by successive summation of the last transitions~\cite[Proposition C.2, formula (28)]{ltint-training-du2023}; for a zero horizon the empty path of mass one remains. The same summation proves the statement about prefixes. Measurability follows from finite products and sums. Formula~\eqref{ltint:p00:src:a10:eq:joint-path} defines the measure as a finite sum of measures on slices: for each $y$ the measure with density $q_z(y)$ with respect to $\mu$ is taken. This proves existence, uniqueness for given $\mu,\kappa$ almost everywhere, and the statements about the marginals. A violation of the protocol makes at least one factor zero. The measurability of the extraction of the length and the status follows from the finiteness of the paths and the measurability of $c$.
\end{proof}

\paragraph{To Statement~\ref{ltint:p00:src:a10:thm:posterior}.}\label{ltint:p00:src:a10:thm:posterior:proof}
\begin{proof}
The mass of $U\times\{h\}$ is obtained by integrating $b_h$ over $U$, and the mass of the next prefix by integrating $b_h k(z,h,a)$. Division by the positive mass gives~\eqref{ltint:p00:src:a10:eq:posterior} and the update formula. The product of the marginal transitions on positive prefixes telescopes to the mass of the path. At the first zero prefix the corresponding factor is zero; all its continuations also have zero mass.
\end{proof}

\paragraph{To Statement~\ref{ltint:p00:f15}.}\label{ltint:p00:f15:proof}
\begin{proof}
Let $P^h,Q^h$ be the continuation laws after the history $h$. For a symbol $a$ and masses $x=k(h,a)$, $y=l(h,a)$ we decompose $xP^{ha}-yQ^{ha}=y(P^{ha}-Q^{ha})+(x-y)P^{ha}$ for $x\geq y$ and symmetrically for $x<y$. Summing the absolute values gives
\[
 \sum_w|xP^{ha}(w)-yQ^{ha}(w)|\leq\min\{x,y\}\cdot2\operatorname{TV}(P^{ha},Q^{ha})+|x-y|.
\]
Since $\sum_a\min\{k(h,a),l(h,a)\}=1-\operatorname{TV}(k(h),l(h))$, summation over $a$ gives
\[
 \operatorname{TV}(P^h,Q^h)\leq(1-\tau_t)\max_a\operatorname{TV}(P^{ha},Q^{ha})+\tau_t
\]
for $|h|=t$, since the right-hand side is monotone in the total variation of the step. Induction over the remaining horizon proves the first inequality. The second follows from the inequality $\prod_t(1-\tau_t)\geq1-\sum_t\tau_t$.
\end{proof}

\section{Grammar of the Verbal Class and Long Proofs of the Language Section}
\label{app:p01}
The appendix contains the complete list of grammar rules of the verbal class, the proof of canonical expressibility, the proofs of Theorem~\ref{p01:t35} and Lemma~\ref{p01:t42}, and the lemma on the unique readability of postfix notation, on which the language of the full signature relies.

\subsection{The Complete List of Rules}
\label{app:p01:grammar}
We use the notation of Subsections~\ref{p01:b01}--\ref{p01:b02}. Square brackets denote an attribute of a nonterminal, and not input text. Each scheme means all and only the instances in the finite declared domains. Words in quotation marks are terminal sequences. A condition attached to a rule is a condition for the presence of the production. For readability we denote nonterminals by capital letters.

\begin{description}
\item[NAME.]
$\mathrm{NAME}[(a,\varepsilon)]\to n_a\mid n'_a$ for all $a\in U$; additionally $\mathrm{NAME}[(A,\varepsilon)]\to n_*$ and $\mathrm{NAME}[(D,\varepsilon)]\to n_*$. There are no other NAME rules.
\item[BASE, UNKNOWN.]
$\mathrm{BASE}[b]\to l_b$ for $b\in B$;
$\mathrm{UNKNOWN}[r]\to l_r$.
\item[NP.]
$\mathrm{NP}[t]\to\mathrm{NAME}[t]$.
For $|w|<J$:
\[
 \mathrm{NP}[(a,w(b,+))]\to
 \text{``successors by'' }\mathrm{BASE}[b]\ \text{``of'' }\mathrm{NP}[(a,w)].
\]
\[
 \mathrm{NP}[(a,w(b,-))]\to
 \text{``predecessors by'' }\mathrm{BASE}[b]\ \text{``of'' }\mathrm{NP}[(a,w)].
\]
\item[WORD.]
$\mathrm{WORD}[(b)]\to\mathrm{BASE}[b]$;
for $1\le|w|<K$:
\[
 \mathrm{WORD}[bw]\to\mathrm{BASE}[b]\ \text{``then'' }\mathrm{WORD}[w].
\]
\item[REL.]
$\mathrm{REL}[b]\to\mathrm{BASE}[b]$;
$\mathrm{REL}[r]\to\mathrm{UNKNOWN}[r]$;
for $1\le|w|\le K$:
\[
 \mathrm{REL}[\operatorname{rel}(w)]\to
 \text{``path by'' }\mathrm{WORD}[w]\ \text{``to''}.
\]
\item[PROP.]
The direct and inverse long forms:
\[
 \begin{aligned}
 \mathrm{PROP}[(t,\rho,t')]&\to
 \text{``some of'' }\mathrm{NP}[t]\\
 &\quad\text{``connected by'' }\mathrm{REL}[\rho]\
 \text{``with some of'' }\mathrm{NP}[t'],\\
 \mathrm{PROP}[(t',\rho,t)]&\to
 \text{``some of'' }\mathrm{NP}[t]\\
 &\quad\text{``connected back by'' }\mathrm{REL}[\rho]\
 \text{``with some of'' }\mathrm{NP}[t'].
 \end{aligned}
\]
For named objects $a,b$ (an abbreviated notation for the attributes $(a,\varepsilon)$, $(b,\varepsilon)$ of the nonterminal NAME) there are short paraphrases:
\[
 \begin{aligned}
 \mathrm{PROP}[(a,E,b)]&\to\mathrm{NAME}[a]\
 \text{``immediately precedes'' }\mathrm{NAME}[b],\\
 \mathrm{PROP}[(b,E,a)]&\to\mathrm{NAME}[a]\
 \text{``follows immediately after'' }\mathrm{NAME}[b].
 \end{aligned}
\]
\item[CONJ.]
$\mathrm{CONJ}[\{p\}]\to\mathrm{PROP}[p]$.
For $|A\cup A'|\le D$:
\[
 \mathrm{CONJ}[A\cup A']\to
 \mathrm{CONJ}[A]\ \text{``and'' }\mathrm{CONJ}[A'] .
\]
\item[LAW.]
For $2\le|w|\le K$:
\[
 \mathrm{LAW}[(r,w)]\to
 \mathrm{UNKNOWN}[r]\ \text{``means path by'' }\mathrm{WORD}[w].
\]
\end{description}
The types NAME and NP are $T$ (NAME contains only names); BASE is $B$; UNKNOWN is $\{r\}$; WORD is $B^{1..K}$; REL, PROP, CONJ, LAW are $R,P,C,L$. A repetition of a member of CONJ is allowed, since the content is a set, and not a sequence. There are no productions with an empty right-hand side. The graph of unary rules between nonterminals is given by the transitions NP$\to$NAME, WORD$\to$BASE, REL$\to$BASE, REL$\to$UNKNOWN, CONJ$\to$PROP and is acyclic. The service ending ``to'' is a word of the language, and not an index of a ready-made boundary of an internal constituent. All formulations of the long PROP mean the existence of a pair, and not universal quantification.

\subsection{Canonical Form and Uniqueness of the Content}
\label{app:p01:canonical}
We prove Theorem~\ref{p01:t11}. The canonical expression of a name is $n_a$. For NP each successive operator adds the prefix ``successors by'' or ``predecessors by'', the lexeme $l_b$, the word ``of'', and the canonical form of the preceding description. For REL a basic lexeme, $l_r$, or the phrase ``path by'' with the lexemes of the word $w$ separated by ``then'' and the ending ``to'' is chosen. PROP uses the complete direct form with canonical NP and REL. CONJ joins the canonical forms of the distinct members by the word ``and'' in a previously fixed linear order on the finite $P$. LAW uses $l_r$, the phrase ``means path by'', and the canonical WORD.

The existence of a tree follows from the corresponding rules by induction on the number of NP operators, the length of WORD, and the number of members of CONJ. No canonical form uses the ambiguous lexeme $n_*$. We establish the uniqueness of the content relative to the expected type of a complete segment.

For NP the first word is either an unambiguous name, at which the expression ends, or one of two distinguishable operators. Then follow ``by'', the unique BASE lexeme, ``of'', and again NP. Induction on the number of operators determines the end of NP and the attribute; a name cannot absorb the subsequent words.

WORD begins with a BASE lexeme. After each ``then'' one more BASE is required; no BASE lexeme equals ``then'' or ``to''. In REL the word is bounded by the ending ``to'', in LAW by the end of the segment. Therefore the attribute of WORD is unambiguous. REL begins with one of the disjoint variants BASE, UNKNOWN, or ``path'', and its kind, length, and attribute are determined uniquely.

The canonical PROP begins with ``some of'', and not with NAME; the short rules are excluded. The first NP has an unambiguous end, after which ``connected by'' and ``connected back by'' are distinguished. The canonical form is direct. REL has an unambiguous end; then follow ``with some of'' and the second NP. The triple is determined uniquely. For short forms with unambiguous names the content is also unambiguous, but for $n_*$ the ambiguity remains.

No PROP rule contains the terminal ``and''. Therefore the cuts of CONJ between PROPs are determined uniquely. All possible binary bracketings form the union of the same one-element sets; by the associativity of union the root attribute is unique. The number of distinct members in each subtree does not exceed $D$, and at least one tree exists. LAW begins with UNKNOWN and the distinguished phrase ``means path by'', after which WORD is unambiguous up to the end of the segment. The truth of a law does not affect its attribute.

Thus the set of contents of the canonical form in the expected type is a singleton. We estimate the length:
\begin{align*}
 |\operatorname{verb}_{\rm NP}|&\le1+4J,\\
 |\operatorname{verb}_{\rm WORD}|&\le 2K-1,\\
 |\operatorname{verb}_{\rm REL}|&\le2+(2K-1)+1=2K+2,\\
 |\operatorname{verb}_{\rm PROP}|&\le2+(1+4J)+2+(2K+2)+3+(1+4J)\\
 & =11+8J+2K,\\
 |\operatorname{verb}_{\rm CONJ}|&\le D(11+8J+2K)+(D-1),\\
 |\operatorname{verb}_{\rm LAW}|&\le1+3+(2K-1)=2K+3.
\end{align*}
The summands correspond to the numbers of words of fixed phrases, lexemes, and separators. For the chosen $N$ the forms are admissible, which completes the proof.

For $J=K=D=3$ and $B=\{E\}$ the estimate 125 is exact for the complete coverage of the speech class of Subsection~\ref{p01:witness}. We choose three distinct propositions with both NPs of depth 3 and a formal relation word of length 3. Such propositions exist: it suffices to distinguish the initial names of the left NPs. By the rules of the grammar any NP of this attribute contains 13 words, and the corresponding REL contains 8. The short forms of PROP are not applicable; the direct long form contains $2+13+2+8+3+13=41$ words, and the inverse form 42. In a CONJ tree with three distinct members at least three PROP leaves and two connectors ``and'' are necessary. Therefore every expression of the given content has at least $3\cdot41+2=125$ words. The canonical form attains this length. A repetition of members does not decrease the necessary number of words.

\subsection{Identification of the Fragment Operator}
\label{app:p01:t35}
We prove Theorem~\ref{p01:t35}. Denote by $k=K\mathbf 1$ and $l=L\mathbf 1$ the columns of row sums; by hypothesis $k_s>0$ and $l_s>0$ for all $s$.

\emph{Item~2.} For a distribution $\pi$ the numbers $\pi k$ and $\pi l$ are positive, so the equality $\Phi_K(\pi)=\Phi_L(\pi)$ is equivalent to the equalities
\[
 f_t(\pi)=(\pi K)_t\,(\pi l)-(\pi L)_t\,(\pi k)=0,\qquad t\in T .
\]
Each $f_t$ is a product of linear forms minus a product of linear forms, that is, a quadratic form on $\mathbb R^S$. Denote by $B_t$ the symmetric bilinear form for which $f_t(x)=B_t(x,x)$. The vectors $\pi_1,\ldots,\pi_n$ form a basis of $\mathbb R^S$: the matrix with rows $\pi_i$ equals $(1-\eta)I+\eta\,\mathbf 1u$, and its eigenvalues $1-\eta$ of multiplicity $n-1$ and $1$ are positive. From $f_t(\pi_i)=0$ and
\[
 f_t\Bigl(\frac{\pi_i+\pi_j}{2}\Bigr)=\frac14\bigl(f_t(\pi_i)+f_t(\pi_j)+2B_t(\pi_i,\pi_j)\bigr)=0
\]
it follows that $B_t(\pi_i,\pi_j)=0$ for all $i,j$. A bilinear form that is zero on pairs of basis vectors is zero, so $f_t\equiv0$ on $\mathbb R^S$ for each $t$, and $\Phi_K(\pi)=\Phi_L(\pi)$ for all distributions $\pi$.

\emph{Item~1.} If $K=\lambda L$, the equality of the operators is given by item~2 of Proposition~\ref{p01:t31}. If all normalized rows of both kernels equal $r$, then $\pi K=(\pi k)\,r$ and $\pi L=(\pi l)\,r$, and both operators are identically equal to $r$.

Conversely, let $\Phi_K=\Phi_L$ on all distributions. The point distribution $\delta_s$ gives the equality of the normalized rows:
\[
 r_s=\frac{K(s,\cdot)}{k_s}=\frac{L(s,\cdot)}{l_s}.
\]
Therefore both operators are mixtures of the same rows:
\[
 \Phi_K(\pi)=\frac{\sum_s\pi_sk_s\,r_s}{\sum_s\pi_sk_s},\qquad
 \Phi_L(\pi)=\frac{\sum_s\pi_sl_s\,r_s}{\sum_s\pi_sl_s}.
\]
Let $r_s\ne r_{s'}$ and $\pi=(\delta_s+\delta_{s'})/2$. The points of the segment between the distinct points $r_s$ and $r_{s'}$ correspond one-to-one to their barycentric coordinates, so the equality of the mixtures implies
\[
 \frac{k_s}{k_s+k_{s'}}=\frac{l_s}{l_s+l_{s'}},\quad\text{that is,}\quad\frac{k_s}{l_s}=\frac{k_{s'}}{l_{s'}} .
\]
Consider the graph on $S$ in which the vertices $s$ and $s'$ are adjacent if $r_s\ne r_{s'}$. If not all rows are equal, the classes of equal rows form at least two parts, and the graph is complete multipartite: vertices of different parts are adjacent, and two vertices of one part are adjacent to any vertex of another part. Such a graph is connected, so the ratio $\lambda=k_s/l_s$ is the same for all $s$, and
\[
 K=\operatorname{diag}(k)\,R=\lambda\operatorname{diag}(l)\,R=\lambda L,
\]
where $R$ is the matrix with rows $r_s$. If, however, all rows are equal, the second alternative of item~1 holds, and the row sums may be arbitrary positive numbers.

\emph{Item~3.} First we compare the answers on the $n$ basis distributions $\pi_i$ of item~2. If at least one answer differs, the operators are not equal. Otherwise we denote the common answers by $r_i$, and the masses of the rows in this basis by
\[
 a_i=\pi_i K\mathbf 1,\qquad b_i=\pi_i L\mathbf 1.
\]
Both masses are positive. If all $r_i$ coincide with one $r$, then $\pi_iK=a_i r$ and $\pi_i L=b_i r$. Since the $\pi_i$ form a basis, all rows of $K$ and $L$ are proportional to $r$, and both normalized operators are constant.

Otherwise the graph joining the indices with distinct answers $r_i\ne r_j$ is connected by the same argument as in item~1. We choose a spanning tree of this graph. For each of its $n-1$ edges we compare the answers on the distribution $(\pi_i+\pi_j)/2$. The equality of the answers means the equality of the barycentric coordinates with respect to the distinct $r_i,r_j$:
\[
 \frac{a_i}{a_i+a_j}=\frac{b_i}{b_i+b_j}.
\]
Consequently $a_i/b_i=a_j/b_j$ on each edge of the spanning tree. By connectedness this ratio is constant, that is, $\pi_iK=\lambda\pi_iL$ for all $i$. The basis property gives $K=\lambda L$. In total at most $n+(n-1)=2n-1$ probes were used; for $n=1$ one suffices.

\subsection{Late Contrast}
\label{app:p01:t42}
We prove Lemma~\ref{p01:t42}. We construct a pair of random strings $(X,X')$ of length $H$ successively by the steps $j=1,\ldots,H$. As long as the prefixes coincide, $X_{<j}=X'_{<j}=u$, the pair of next symbols $(X_j,X'_j)$ is chosen according to a maximal coupling of the laws $q(\cdot\mid u)$ and $q'(\cdot\mid u)$, that is, according to a joint law with these marginals for which
\[
 P\bigl(X_j\ne X'_j\bigm|X_{<j}=X'_{<j}=u\bigr)=D_j(u);
\]
such a coupling exists for any two laws on a finite set \cite{p01-lindvall1992}. After the first divergence the strings continue independently, each according to its own one-step laws. At each step $X_j$ is chosen according to the law $q(\cdot\mid X_{<j})$, and $X'_j$ according to the law $q'(\cdot\mid X'_{<j})$, so $X$ has the law $Q$ and $X'$ has the law $Q'$. A coinciding prefix $u$ has positive probability under both laws, since it is a prefix of both the string $X$ and the string $X'$.

For any set of strings $Z$
\[
 |Q(Z)-Q'(Z)|=|P(X\in Z)-P(X'\in Z)|\le P(X\ne X'),
\]
so $\operatorname{TV}(Q,Q')\le P(X\ne X')$. To estimate the probability of divergence we denote by $E_j$ the event of coincidence of the first $j$ symbols, and by $d_j$ the maximal conditional divergence defined in the lemma. Then
\[
 P(E_j)=\mathbb E\bigl[\mathbf 1_{E_{j-1}}\bigl(1-D_j(X_{<j})\bigr)\bigr]
 \ge (1-d_j)P(E_{j-1}),
\]
where the integrand is taken to be zero outside $E_{j-1}$. If there is no common attainable history, then $P(E_{j-1})=0$ and the inequality also holds. Since $P(E_0)=1$, successive application of the estimate gives
\[
 P(X\ne X')\le 1-\prod_{j=1}^H(1-d_j).
\]
The subsequent inequalities of the lemma follow from $1-\prod_j(1-d_j)\le\sum_j d_j$. If for all $j$ we have $d_j<1-(1-d)^{1/H}$ with $d>0$, then the product is greater than $1-d$, which contradicts $\operatorname{TV}(Q,Q')\ge d$. A nonzero maximum is attained on a common history. The linear estimate follows from Bernoulli's inequality. If the first laws coincide, then $d_1=0$, and $H-1$ essential factors remain in the product.

\subsection{Unique Readability of Postfix Notation}
\label{app:p01:postfix}
\begin{lemma}[Unique readability of postfix notation]\label{p01:t52}
Let each symbol $\sigma$ of a finite alphabet be assigned an arity $\operatorname{ar}(\sigma)\ge0$, and let terms be defined inductively: if $t_1,\ldots,t_m$ are terms and $\operatorname{ar}(\sigma)=m$, then $t_1\cdots t_m\sigma$ is a term. We set
\[
 \omega(\sigma)=1-\operatorname{ar}(\sigma),\qquad W(z)=\sum_{i=1}^{\ell}\omega(z_i)
\]
for a string $z=z_1\cdots z_\ell$. Then
\begin{enumerate}
\item $W(t)=1$ for each term $t$, and $W(z)\ge1$ for each nonempty prefix $z$ of a term;
\item no term is a proper suffix of another term;
\item each term is written uniquely in the form $t_1\cdots t_m\sigma$ with terms $t_1,\ldots,t_m$, and therefore has a unique parse tree.
\end{enumerate}
\end{lemma}
\begin{proof}
Item~1 is by induction on the construction. For a term $t=t_1\cdots t_m\sigma$ we have $W(t)=m+(1-m)=1$. A nonempty prefix of $t$ either equals $t$ or has the form $t_1\cdots t_{i-1}z'$, where $z'$ is a nonempty prefix of the term $t_i$; its weight equals $(i-1)+W(z')\ge1$ by the induction hypothesis.

Item~2: if $t=zt'$ with a nonempty $z$ and terms $t,t'$, then $W(z)=W(t)-W(t')=0$, whereas $z$ is a nonempty prefix of the term $t$, which contradicts item~1.

Item~3: the last symbol $\sigma$ of a term and the number of arguments $m=\operatorname{ar}(\sigma)$ are determined by the string itself. Let $t_1\cdots t_m=t'_1\cdots t'_m$ for terms $t_i,t'_i$. The terms $t_m$ and $t'_m$ are suffixes of one string, so one of them is a suffix of the other, and by item~2 they are equal. Discarding them and repeating the argument, we obtain $t_i=t'_i$ for all $i$. The uniqueness of the parse tree follows by induction on the length of the term.
\end{proof}
The typed terms of the language of the full signature (Subsection~\ref{p01:b07}) are a particular case: the type of each subterm is determined by its last symbol, and the correctness of the types is a property of the unique parse tree. The conditions of item~1 together characterize terms; this is the classical fact about the unique readability of Polish notation \cite{p01-enderton2001}, and here only their necessity is used.

\subsection{Narrowing of Variants by Text and by Hierarchy}
\label{app:p01:ladder}
We prove Lemma~\ref{p01:ya5}.
\begin{proof}
Item~1: for $P(xy)>0$ we have $\Omega_{xy}\subseteq\Omega_x$. If $\mu(E_k=\tau,\Omega_x)=0$, then $\mu(E_k=\tau,\Omega_{xy})=0$; hence the inclusion of the carriers. The formula of conditional refinement is obtained from Theorem~\ref{p01:t39} with the accumulated type $E_k$. For fixed $k$ the inclusion of cylinders gives the narrowing of the carrier under the continuation of the text.

Item~2: by Definition~\ref{p01:ya3} the event $E_{k+1}=(\tau,t)$ is the intersection of the events $E_k=\tau$ and $T_{k+1}=t$. For a positive conditional mass of $E_k=\tau$ the product rule for conditional probabilities on $\Omega_x$ gives the formula of the lemma; for zero mass all refinements have zero mass. Summation over $t$ gives the addition law over embedding (Lemma~\ref{p01:ya4}) in the conditional language.

Item~3: if the unit $E_k=\tau$ is recognized exactly, then $r^k_x(\tau)=1$, and by item~2 each element of $\Pi_{k+1}(x)$ has the form $(\tau,t)$. Each positive refinement has a positive unconditional mass, $m_{k+1}(\tau,t)>0$, so the number of such refinements is not greater than $K_k(\tau)$. These conclusions do not require monotonicity of the number of types of different levels.
\end{proof}

\section{Additional Proofs and Realization Conditions of the Invariants}\label{p03a:appendix}
This appendix supplements Chapter~\ref{p03a:chapter} with proof details. It introduces no additional hypotheses for the general statements of the chapter.

\subsection{Joint marked diagrams}\label{p03a:diagram}

This is a specialization of the alignment of internal coordinates (Definition~\ref{ltint:p00:f06}) and of the compatible action on the computation (Theorem~\ref{ltint:p00:src:a08:thm:compatibility}) to a marked graph with additional linear contracts.

Let a computational object contain typed vertices $W_v$, linear arrows $A_e:W_v\to W_w$, references, spaces of shifts, prefix flags, and anchored external boundaries. The alignment is described by one system of equations

\[
C_wA_e=A'_e C_v,
\]

where the maps $C_v$ are invertible and satisfy all markings and linking constraints. For the full linear group and linear conditions on the markings, this is an affine space of solutions with the requirement that the determinant of each map be nonzero. For a finite number of arrows, this is an exact finite check. If the constraints themselves are nonlinear, they cannot be replaced by a linear system alone.

For an orthogonal group, the corresponding criterion is constructed as follows.

Let $L$ --- the joint space of admissible shifts in the state space $\mathcal M$, and let $P_L$ --- the orthogonal projector onto it. The blocks of $P_L$ between copies of $W_v$ are represented by additional arrows of the graph, the projectors onto marked subspaces by endomorphisms, and the components $(I-P_L)m$ by marked vectors. Thereby the problem reduces to a simultaneous orthogonal isomorphism of a system of linear maps. To fix the external coordinates, arrows are introduced from a common one-dimensional space to all external spaces, given by their standard basis vectors. The marked vectors are also given by arrows from the same source. Its orthogonal transformation has only a common sign $\pm1$.

Embed the arrows and the projectors of the vertices into the space of endomorphisms of the direct sum $\bigoplus_v W_v$, including the one-dimensional source, and add the transposed maps. Let $D$ --- the sum of the dimensions of all these spaces. It suffices to compare the traces of all words of length at most $L(D)$ from Section~\ref{p03a:joint}: the hull of pairs of words stabilizes no later than at length $2D^2-1$, and the bounds of Shitov and Sprung from the proof of Theorem~\ref{p03a:t7} apply to the generated algebra of block-diagonal pairs of order $2D$. Therefore any one of the estimates entering the definition of $L(D)$ suffices. From the criterion of simultaneous orthogonal similarity \cite[Corollary~2.3]{p03-jing2015} and its variant for systems of maps \cite{p03-futorny2017}, a single orthogonal intertwiner is obtained. The projectors of the vertices ensure its block-diagonal form. The conditions on the fixed external coordinates are recovered by eliminating the common sign. We obtain an exact criterion for the declared orthogonal group; additional nonlinear constraints are verified separately.

Indeed, if the map of the common source equals $\varepsilon=\pm1$, the basis arrows give $C_ve_j=\varepsilon e_j$ on the external spaces, and the arrows of the references give $C_va=\varepsilon a'$. Multiplying all maps, including the map of the source, by $\varepsilon$ preserves the linear intertwiners and ensures the required fixing of the bases and references. Independent signs of different sources would not ensure this property. The bound on the length of words is obtained from the joint algebra of pairs of words and not from the separate spectra.

\subsubsection{Fixed readers and shared parameters}\label{p03a:parameters}

For a fixed set of affine readings combined into one map $R$, the stabilizer of the states is described by the condition $Rg(x)=Rx$. Decompose the space into a complement to $K=\ker R$ and $K$. Then all invertible affine alignments have the form

\[
g(h,k)=(h,Ah+Bk+c),\qquad B\in GL(K).
\]

For arbitrary bijections, the form is $g(h,k)=(h,\psi_h(k))$, where each $\psi_h$ is a bijection of the corresponding fiber; the required joint regularity and causality are verified separately. If $R$ is injective, a fixed reader does not admit a nontrivial action on the full state, but a consistent transformation of the reader itself remains possible.

Suppose that, instead of fixed readings, the parameters of an affine operator $r_a(x)=W_ax+b_a$ are compared under the alignments $x'=A_ax+c_a$, $y'=B_ay+d_a$. The necessary and sufficient condition of compensation on the full independent space
 has the form

\[
W'_a=B_aW_aA_a^{-1},
\]

\[
b'_a=B_ab_a+d_a-W'_ac_a.
\]

Collect all the coefficients into a common vector $p$. If the admissible family of shared parameters is given by an affine subspace $p_0+\mathcal V$, the induced invertible affine map $p\mapsto Mp+t$ preserves the family if and only if $M\mathcal V=\mathcal V$ and $Mp_0+t-p_0\in\mathcal V$. This is a check of the entire joint family, including the shared matrices, the fixed coefficients, and the links between layers, and not of individual free matrices.

In particular, when two matrices are linked by transposition $W,W^T$ and $W$ varies freely, the conditions of the four linear alignments $A,B,C,D$ reduce to

\[
D=\lambda A^{-T},\qquad C=\lambda B^{-T},\qquad \lambda\ne0.
\]

This is obtained by substituting all matrix units into the equality $(BWA^{-1})^T=DW^TC^{-1}$. Transposition requires duality of the alignments but does not by itself require orthogonality. With the additional identifications $C=B,D=A$, a general conformal condition arises; the scale is fixed only by additional constraints.

On a finite family of labeled states  $\Lambda$  coincidence of the affine hulls of the tables assembled simultaneously over texts and positions is a criterion for a single common invertible affine map of channels. For a residual step with a fixed table of internal features $H_*$ and a free common output, the required correction $Y-X$ is realizable if and only if

\[
\operatorname{row}(Y-X)\subseteq\operatorname{span}(\operatorname{row}H_*,1).
\]

In the absence of a free bias, the constant is excluded. This is an exact criterion of realizability on the given table. If the parameters are linked, all the coefficient equations are combined and the whole finite computational diagram is checked. Equality of the reached tables does not guarantee full operator equivalence outside these tables.

For a family $F_p(x)=F_0(x)+L_xp$ with a common input alignment $g$ and a bijection of admissible parameters $T$, two maps on the common set of pairs $(x,p)$ are considered: $F_p(x)$ and $F'_{T(p)}(g(x))$. If both maps are surjective onto the corresponding domains, a unique invertible output alignment exists if and only if these maps have the same fibers. Regularity requires additional conditions on quotient maps or on the function algebras of Secs.~\ref{p03a:fullstates} and \ref{p03a:diff}. If $T$ is affine, the output alignment is affine on each plane $F_0(x)+\operatorname{im}L_x$; the presence of one full output plane forces global affinity. Conversely, for an affine output alignment, the joint linear observations of the target parameter determine the affine action $T$ up to their common kernel; for a zero kernel, $T$ itself is affine. These criteria refer to one joint parameter with preserved links and not to independent reparameterizations of each vertex.

For fixed affine local readers with linear parts $R_j$ on the full product of independent inputs, the condition for a causal affine map to preserve the reading has the form
\[
 R_j A_{jj}=R_j,\qquad R_j A_{jt}=0\quad(t<j),\qquad R_jc_j=0.
\]
The diagonal blocks $A_{jj}$ must be invertible. For a family $F_p=F_0+L_xp$ and one common map of parameters $T$, the fibers are compared on all pairs $(x,p),(y,q)$ and not separately for each $p$. If $T$ is affine on a proper affine domain of parameters, then on each full plane $F_0(x)+\operatorname{im}L_x$ the output alignment is affine when the kernels of the corresponding coefficient maps coincide. A full-rank plane forces global affinity. Otherwise compatibility on intersections and coverings is necessary. Conversely, a joint map of parametric readings determines $T$ up to a common kernel, and for a zero kernel $T$ is affine. These conditions do not permit an arbitrary independent replacement of linked parameters.

\subsection{The coefficient space of causal mixing}\label{p03a:coeff}

To prove the realizability of shifts, one must first determine which coefficients are available for fixed mixing matrices.
\begin{proposition}[Coefficient image of causal mixing]\label{p03a:p2}

Let a profile admit a family of fixed causal matrices $A^h$, a common local map $v:E\to\mathbb R^r$, and independently chosen linear output maps $O_h:\mathbb R^r\to E$. The correction to the state has the form

\[
p_i(x)=\sum_{j\leq i}B_{ij}v(x_j),
\]

\[
B_{ij}=\sum_h A^h_{ij}O_h.
\]

If $T=\operatorname{span}\{A^h\}$, then the space of reachable coefficients is exactly $T\otimes\operatorname{Hom}(\mathbb R^r,E)$.

\end{proposition}
\begin{proof}

Each matrix entry of the output map gives a scalar linear combination of the $A^h$. Conversely, a decomposition of the required matrix entries into linear combinations of the $A^h$ defines the corresponding entries of the independent $O_h$.
\end{proof}

This is an exact criterion for the coefficients, not a mandatory characterization of all functions on the degenerate image of $v$. All the matrices must be jointly reachable in one profile, and their choice must be consistent across lengths. For the subsequent construction, it suffices that $T$ contain the required causal differences of matrix units. Full controllability by all matrices with a common row sum is only one sufficient condition. A sufficient condition of completeness is proved in Lemma~\ref{p03a:l4}; a realization of this condition is given in Appendix~\ref{p03a:r2}. It is not assumed to hold in an arbitrary profile.

\begin{lemma}[Sufficient condition for completeness of the causal coefficient space]\label{p03a:l4}

Let $N$ --- a fixed context limit, and $T_N$ --- the space of lower triangular matrices with one common row sum. Let normalized matrices be reachable in the profile for each tuple $a=(a_0,\dots,a_{N-1})$ from an open rectangle of positive relative potentials:

\[
A(a)_{ij}=\frac{a_{i-j}}{\sum_{l=0}^{i-1}a_l}\quad (1\le j\le i\le N).
\]

For $j>i$ the entries are zero. If it is permitted to choose $1+N(N-1)/2$ independent heads simultaneously and the same set of parameters is applied on shorter lengths, then the matrices of the heads can be chosen so that their linear span equals $T_N$.

\end{lemma}
\begin{proof}

All such matrices have row sum 1. Changing only $a_{i-1}$ leaves the preceding rows unchanged; the difference in the $i$-th row is proportional to the difference between the new coordinate direction and the normalized vector of the preceding potentials. Varying the latter inside the open rectangle gives a relatively open subset of the simplex: in a neighborhood of a fixed tuple, one can keep the sum of these potentials and vary them in the corresponding hyperplane. Therefore one can choose $i-1$ affinely independent normalized vectors. Their differences with the new coordinate vector are linearly independent: if a linear combination vanishes, then first the sum of its coefficients is zero (by the new coordinate), and then the affine dependence of the original vectors follows, so all the coefficients are zero. These differences span the space of row directions with zero sum. Successive correction of the rows from the first to the last, after the common sum is fixed, gives all matrices of $T_N$. The dimension of this space equals the number of permitted heads in the condition: one common row sum and $i-1$ free coordinates in each row $i$. Therefore a finite basis consisting of reachable normalized matrices themselves is chosen in advance; no limiting concentration of weights is required.
\end{proof}

Surjectivity of the map of relative scores and the presence of a nonempty open positive interval in the image of each potential are sufficient. For example, for linearly independent relative features, a free functional sets their scores independently. This is a conditional sufficient resource, not a minimal universal threshold. For linked outputs, bounded features, or another mask, the reachable image must be computed separately. A verification of the sufficient condition in a specific profile is given in Appendix~\ref{p03a:r2}.

The linear summation of heads and the relation of position-dependent attention to convolution are considered in \cite[Theorem~1, Lemmas~1--2]{p03-cordonnier2020}. Here an exact finite space of normalized strictly positive causal matrices with a common row sum is established. This condition is sufficient for the subsequent construction of shifts; it is not a necessary universal number of heads.

\subsection{Joint shifts and fiber groups}\label{p03a:shifts}

\subsubsection{The joint image of shifts}\label{p03a:shiftimage}

Let $\mathcal M$ --- the direct sum of the state spaces of all labeled compared slots (texts, positions, boundaries). Let $L\subseteq\mathcal M$ --- the actual joint linear image of the admissible compensable changes. If a group of linear alignments induces a map $C_{\mathcal M}$ and carries $L$ to $L'$, then the comparison by the free translations from these spaces has an exact criterion

\[
C_{\mathcal M}L=L',\qquad m'-C_{\mathcal M}m\in L'.
\]

All references, fixed readers, and markings must also be aligned. For an orthogonal action, one can store $P_L$ and the remainder $(I-P_L)m$, and then apply the joint criterion of Sec.~\ref{p03a:diagram} to their blocks, reader subspaces, and references. For a nonorthogonal action, a joint linear transporter with the invertibility condition is applied, not orthogonal conjugation of the projectors.

$L$ cannot be replaced by the product of its projections. For example, the space of admissible shifts $\{(h,h):h\in S\}$ preserves the difference of two states; independent elimination of each summand would destroy this difference. For finite-dimensional spaces of functions on a full, possibly infinite domain of inputs, the pairwise check reduces to the finite-dimensional hull of all coordinates of the two traces and of the generators of the joint shifts. The existence of such a finite-dimensional hull does not mean that its exact basis is accessible from an arbitrary number of probes.

\subsection{Joint actions of channels, shifts, and readers}\label{p03a:jointapp}
\subsubsection{Channel actions and reference shifts}\label{p03a:shiftjoint}

In the notation of Theorem~\ref{p03a:t5}, set $S=\operatorname{row}H_*$, $\Pi=P_{S^\perp}$, and combine the references and the late remainders into the matrix

\[
W=[X_1,\ldots,X_k,Z_{k+1}\Pi,\ldots,Z_n\Pi].
\]

Let $V$ --- the actual linear reader of the reference features. For a consistent change of channels $C$ and of reading coordinates $D$, one requires $V'=DVC^{-1}$ and covariance of the local operator, so that $H'_*=(I\otimes D)H_*$ and $S$ is indeed preserved. For independent free shifts we have two complete classifications:

\begin{itemize}
\item for $C\in O(d)$, $D\in GL(r)$ --- $\operatorname{rank}V$, $W^TP_VW$, $W^T(I-P_V)W$, where $P_V$ projects onto the row space of $V$;
\item for the full $C\in GL(d)$ and a compatible operator contract --- $\ker W$, $\ker(VW)$, $\operatorname{rank}V$.
\end{itemize}

In the first branch, equality of two Gram matrices gives isometries of the visible and invisible parts, extendable to the whole space. In the second branch, coincidence of kernels allows us to align $VW,V'W'$, and coincidence of ranks --- to extend the alignment to the image of the reader. After that, Theorem~\ref{p03a:t8} with the trivial flag gives the required map $C$. In both branches, the remaining difference of the late tables lies in $S$ and is eliminated by one admissible shift. Cases of incomplete rank are not excluded. These formulas do not extend to an arbitrary nonorthogonal change of coordinates with an unchanged local operator: its covariance must be proved.

If a reduced object is studied in which $S$ is stored but not the specific matrix $V$, the complete invariants become $(S,W^TW)$ or $(S,\ker W)$ for the stated actions. For fixed references and $S$, the dimension of the late quotient equals $(n-k)d(m-\dim S)$ for $m$ labels and the same width $d$. If $V$ is forgotten entirely, the maximal common invariant of all declared shifts is obtained by factorization over the linear span of all $S_V$ and not over one chosen $S_V$. This is a classification of the generated group and not of the nontransitive one-step relation of Theorem~\ref{p03a:t6}.

A more general normalizer of the reference group $g_B(a,z)=(a,z+Bh(a))$ among invertible causal linear maps $A(a,z)=(Pa,Ra+Sz)$ is characterized by the condition of equality of the hulls of the components $h(Pa)$ and $h(a)$ under independence of the original components. This follows from the computation $Ag_BA^{-1}(a,z)=(a,z+SBh(P^{-1}a))$. A narrow classification of a specific normalizing operator and the corresponding flag of late states require additional properties of $h$; examples of sufficient conditions are given in Appendix~\ref{p03a:realization}. These properties are not assumed for every normalizer.

\subsubsection{Fiber structure of local operators}\label{p03a:localfiber}

Let $N:X\to Y$ --- an arbitrary local operator on the declared domain, $Y$ --- its image, and suppose that the collection of actual affine readers separates the points of the affine hull of $Y$. For compensated readers $r,r'$ with injective restrictions to the corresponding affine hulls, the equality $r'N'g=rN$ for a bijection $g$ is equivalent to the existence of a unique affine alignment $C$ of the images satisfying $N'g=CN$ and $r'C=r$. When the separating power of the whole family of readers is proved and the map is common, independent of the parameter, the same conclusion is possible even if an individual reader is not injective. The existence of the base map $C$ does not guarantee the existence of a continuous lift $g$ along the fibers.

For a given product $X\simeq Y\times K$ of the required regularity and a free admissible action in the fibers, the local group is a semidirect product of the group of fiber transformations and the group of admissible base alignments. Without such a trivializing product, the splitting does not follow.

If the full step has a proven form $F_p(y,k)=(f(y),k+b_p(y))$, the alignment $g_l(y,k)=(C_l(y),\psi_l(y,k))$ is equivalent to two equations:

\[
C_{l+1}f=f'C_l,
\]

\[
\psi_{l+1}(f(y),k+b_p(y))=\psi_l(y,k)+b'_{T(p)}(C_l(y)).
\]

If $b_p(y)$ varies freely over the entire fiber space, the parametric map is common, and $g_l$ does not depend on $p$, these equations force $\psi_l$ to be affine in $k$: subtracting the equalities for two parameters turns the differences into translation-invariant increments, and a continuous additive function is linear. If the changes cover only a subspace, linearity is mandatory only along the proven joint space of increments. For a linked family, all the equations must be consistent with one parametric action. This is a general operator result; special classifications of specific local operators are obtained only when their additional conditions hold.

The formula $V'=DVC^{-1}$ refers to the case in which the input of the reading operator and the residual space have the same alignment of coordinates. In the general typed case, a map $C_W$ acts on the input of the reader, where
\[
 \nu(Cx)=C_W\nu(x),\qquad V'=DV C_W^{-1}.
\]
The completeness of special formulas for a narrower or linked action requires a separate proof. The joint image of shifts is not replaced by its projections.

For a fixed $N$ and an affine reader $r(y)=Ly+b$, separation of the normalized image $Y$ is equivalent to the condition
\[
 \ker L\cap(Y-Y)=\{0\}.
\]
Injectivity on the space of directions $\operatorname{aff}Y$ is sufficient but not necessary. In the compensated branch, injectivity of $r,r'$ on $\operatorname{aff}Y,\operatorname{aff}Y'$ ensures a unique affine base alignment
\[
 C=(r'|_{\operatorname{aff}Y'})^{-1}\circ r|_{\operatorname{aff}Y}.
\]
Equality of the observable images gives coincidence of their affine hulls; then $N'g=CN$. For an arbitrary bijection, a lift exists if and only if the corresponding fibers are equinumerous. Continuity and smoothness require additional conditions. Instead of individual injectivity, it suffices to have a full joint space of affine readings with a constant on the proper affine hull of the image, for common $g,T$, fixed $N$ and observations, and a surjective map $T$: equality of the spaces of preimages in both directions gives $C$ and $C^{-1}$. The splitting of the group into a semidirect product follows only under a trivialization $X\simeq Y\times K$ of the necessary regularity, when the canonical lift $(Cy,k)$ is a homomorphism. Residual connections, bypass branches, and shared parameters may violate this splitting. For a fixed chain with proper quotient surjections of the prefixes, joint preservation of the trace $J(g_0x)=J(x)$, preservation and reflection of all equality relations of the prefixes, and the equality $P_mg_0=P_m$ give a unique lift. For $g_0=I$ and surjective prefixes, all internal maps are the identity.

For a proven skew composition $F_p(y,k)=(f(y),k+b_p(y))$, precisely an affine splitting of the state space is required; one topological trivialization is not sufficient. Let the increments $b_p(y)-b_{p_0}(y)$ of an affine family of parameters form a linear space $L_y$. Subtracting the alignment equations gives $\psi(z+v)-\psi(z)=A_yv$ for $v\in L_y$. Additivity and continuity give the linearity of $A_y$, and injectivity of $\psi$ gives injectivity of $A_y$. For several $y$ in one fiber of $f$, compatibility on the sum of the spaces $L_y$ is required. For $L_y=K$, equal dimensions, and surjectivity of $f$, the following formulas are obtained
\[
 \psi_\ell(y,k)=A_\ell(y)k+c_\ell(y),
\]
\[
 A_{\ell+1}(f_\ell y)=A_\ell(y),
\]
\[
 b'_{T(p)}(C_\ell y)=A_\ell(y)b_p(y)+c_{\ell+1}(f_\ell y)-c_\ell(y).
\]
In them, one and the same parameter map $T$ must preserve all links and fixed boundaries; the required regularity is part of the alignment conditions.

\subsection{Local algebras and multiplicities}\label{p03a:multiplicity}
We obtain a system of quotient algebras $\mathcal B/J_{l,i}$ with natural maps. The set of real zeros of $J_{l,i}$ is the relation of equality of states, but the ideal itself also retains information about multiplicities.

Fix an input $x_0$. In the ring of smooth germs $\mathcal O_{x_0}$ with maximal ideal $\mathfrak m$, set $I_{l,i,x_0}=\langle P_{l,i}(x)-P_{l,i}(x_0)\rangle$. Define the finite local invariants

\[
h_{l,i,x_0}(q)=\dim_{\mathbb R}\mathcal O_{x_0}/(I_{l,i,x_0}+\mathfrak m^{q+1}).
\]

These are the sizes of truncated local algebras. They are computed in the space of Taylor polynomials of degree at most $q$, hence they are bounded by $\binom{D+q}{q}$. In depth, $h$ does not decrease; in the prefix length, it does not increase for a fixed input domain. At first order, $h(1)=1+D-\operatorname{rank}DP_{l,i}(x_0)$. The rank is only the first term of a richer system of local invariants.

In the example of Sec.~\ref{p03a:rank}, the ideals at zero equal $(x^3)$ and $(x^9)$, since the leading coefficient of the composition $H\circ H$ is nonzero and its order equals nine. The corresponding local algebras have dimensions 3 and 9, and the truncated dimensions equal $\min(q+1,3)$ and $\min(q+1,9)$. Already for $q=3$ they differ. At the same time, all the sets of fibers and the ranks of the derivatives coincide. This is a concrete differential-algebraic invariant of the intermediate representation, not a complete smooth invariant in all cases. The apparatus of local algebras and germs itself is known; the specific application consists in distinguishing the multiplicities of two chains with the same external function. Membership of a specific operator in a smooth or analytic class is verified separately.

\subsubsection{The intrinsic second derivative}\label{p03a:second}

Let $F'\circ g=h\circ F$, where the operators and the invertible alignments have regularity $C^2$. At a point $x$, set $L=DF_x$. Then the form

\[
\mathrm{II}_x:\ker L\times\ker L\to Y/\operatorname{im}L,
\]

\[
\mathrm{II}_x(v,w)=[D^2F_x(v,w)]
\]

is covariant under all such alignments. The second chain rule contains a term $DF' D^2g$, which vanishes in the quotient by the image of the derivative, and a term $D^2h[Lv,Lw]$, which vanishes on the kernel of $L$. Therefore we obtain an exact form on the invariant spaces of the kernel and the cokernel. For a fixed output, it is permissible to consider all input tangent directions in the same quotient; for full rank, the quotient or the kernel may be zero.

The intrinsic derivative of a singular map is a known tool of singularity theory (Boardman, 1967 \cite{p03-boardman1967}). Here precisely its particular form is applied to typed computational interfaces; no general mathematical novelty of this tool is claimed. The regularity $C^2$ is an additional condition of this result only and not a new requirement on all transformers.

\subsection{Singular analytic fibers}\label{p03a:analytic}

Under an additional analytic contract, there is another criterion that does not require a Lipschitz estimate of the induced field. Let $H_l(\theta,x,y)=P_l(\theta,x)-P_l(\theta,y)$, and let $\mathcal L_v$ --- the derivative along an analytic parametric field. For each equal pair $H_l=0$, preservation of equality along a connected interval of the analytic flow is equivalent to

\[
\mathcal L_v^j H_l(\theta,x,y)=0\quad\text{for all }j\ge1.
\]

This follows from analytic uniqueness. All the declared equal pairs and both sides of the flow must be checked. Smoothness without analyticity is not sufficient for this argument.

Noetherianity of the ring of analytic germs gives a local reduction to a finite order for a fixed field. The ideals generated by the components $H_l,\allowbreak\mathcal L_v H_l,\ldots,\allowbreak\mathcal L_v^N H_l$ stabilize; after stabilization, the derivative of each generator is expressed through a finite set of generators. On a common neighborhood we obtain a homogeneous linear system along the flow in which a zero initial vector remains zero. On a compact set of initial triples, one can take the maximum of finitely many local orders. A global uniform bound on an arbitrary noncompact domain does not follow from the local Noetherianity of analytic germs.

The principle of stabilization of the ideal of successive Lie derivatives and of a finite criterion for invariance of the zero set is itself known from the theory of differential radicals \cite[Theorems~1--2]{p03-ghorbal2014}. For polynomial equations and a polynomial field, stabilization occurs already in the global polynomial ring; therefore, for a fixed field and equations, a single finite order is obtained. The reduction to a linear homogeneous system and its generalization to function languages with a computable differential radical are considered in \cite[Condition~(R), Theorems~4.3,~4.5]{p03-platzer2020}. For arbitrary analytic prefixes, local stabilization in the ring of germs is used here; the existence of a global polynomial realization or of a computable differential radical is not assumed. Applying this apparatus to equal pairs of inputs of prefix computations additionally requires preserving the fixed terminal function and verifying the conditions of interblock alignment.

If the regular part of the set $H_l=0$ is dense in it, tangency of the field to this regular part, supplemented by analyticity, is sufficient: the local flow on a smooth submanifold preserves equality, all derivatives vanish there, and by density they vanish on the entire set. Another exact formulation uses preservation of the local ideal of all analytic functions vanishing on the set of equal pairs. This ideal should not be replaced by an arbitrary set of written equations: for the equation $t^2=0$, its derivative along $\partial_t$ equals zero at zero, but the flow itself leaves the zero set. Thus, in the singular case, a simple check of the first derivative may be insufficient. The general Noetherian and analytic facts are known mathematics; the relation to the actual prefix fibers is the content of the research step.

In the condition of joint lift, the parameter space and the space of the group are metrizable; in another topology, the quotient-map condition for the product is necessary. For integration, the full surjective prefixes of each compared cut and length, $C^1$ regularity in the parameters, and the field on an internal connected parametric manifold are used. Continuous dependence of the solutions ensures continuity of the lift but not smoothness of the inverse map.

Analytic identity is applied on a connected interval of the analytic flow in both directions of time. Under stabilization $I_N=I_{N+1}$, a finite number of equalities of germs is realized on a common neighborhood. The vector of generators $G$ satisfies a linear homogeneous system of differential equations along the flow. On a compact set of initial triples, a finite cover gives a common order only for this set; preservation and reflection of equality requires checking the forward and backward initial points.

The regular part $Z=H^{-1}(0)$ consists of the points of full rank of $DH$ in all the joint variables. Tangency of the field $W=(v,0,0)$ ensures local invariance of a smooth submanifold. Density carries the vanishing of all derivatives along the field, and analyticity extends this equality along the interval. A sufficient condition through ideals refers to the ideal of all analytic functions vanishing on $Z$, and not only to the chosen equations. For example, for $t^2=0$ the derivative along $\partial_t$ at zero equals zero, but the flow does not preserve the zero set. For the construction of alignments by Theorem~\ref{p03a:t10} and Proposition~\ref{p03a:p6}, their conditions on the full domains, surjectivity, and topology are preserved; stationarity of the terminal map is required for preservation of the external function. These conditions do not follow from invariance of the set of equal pairs.

\subsubsection{Local description of parametric classes}\label{p03a:localparam}

In an open domain of parameters of constant maximal rank of the terminal differentials, there exists a finite set of $r$ scalar terminal observations with independent derivatives that locally completely determines the terminal function. Indeed, independence persists in a neighborhood, and all the remaining differentials lie in their hull. By the constant rank theorem, one can take local coordinates $(z,k)$, where $z$ are the chosen observations, and all terminal observations are constant along connected local slices $z=\mathrm{const}$. If, in addition, all prefixes are invertible on this open domain, Theorem~\ref{p03a:t10} gives local classes of broad alignment of dimension $p-r$. This is not global identifiability of the model, not a universal list of probes, and not a result for all singular parameters.

\subsubsection{Canonical representatives and their limits}\label{p03a:canonical}

For a semialgebraic group acting semialgebraically on a finite-dimensional marked object, the orbits are semialgebraic by the Tarski--\hspace{0pt}Seidenberg theorem. For a nonempty semialgebraic subset of the line, a canonical choice can be defined by the minimum of a finite set or by the first open interval component of its interior, choosing an interior point from the endpoints of the interval. Applying the rule successively to projections and the corresponding slices, we obtain one representative of each class. This is a complete invariant, but not necessarily continuous or computationally accessible for arbitrary real coefficients.

The same procedure works in any o-minimal structure, in particular in the real field with the exponential by virtue of Wilkie's theorem \cite{p03-wilkie1996}. If the actual prefix functions, the parameter space, and the comparison conditions are definable in one such structure, the formula of Theorem~\ref{p03a:t10} for all cuts and lengths defines a definable equivalence relation. The canonical representative of its class is a finite-dimensional complete invariant. Injectivity of the prefixes is not required, but their topological conditions and the fixed external boundaries are. Effective quantifier elimination for the real exponential does not follow from definability. The same principle of definable choice gives a canonical choice of a distinguishing input or pair of inputs for inequivalent objects, and not one finite universal set of checks. This is an additional classification of parametric classes and not a replacement for the structural invariant of the intermediate boundary.

For a compact linear action on a finite marked tensor space, complete invariants can be obtained by averaging polynomial functions over the normalized Haar measure. Completeness follows from the separation of distinct compact orbits by polynomials and from averaging, and finiteness of the set from the Noetherianity of the polynomial ring on the pair of compared objects. This is a known general apparatus of compact groups and not a new theorem about transformers. Under an additional contract, a reduction of the complete analytic diagram to a finite set of derivatives is possible in the presence of a finite differential-polynomial lift. Finite termination of the closure of the ideal under derivatives is a known method of algebraic observability and identifiability \cite{p03-ident2021}. For nonanalytic operators, equality of all derivatives at one point does not guarantee global equality. The general apparatus is not declared here to be a proof of the maximal physical group.

For canonization, a definable choice of a representative is applied that depends on the class and not on a point of the class; see \cite[Theorem~4.1, Corollary~4.2]{p03-starchenko}. Neither continuity nor effective computation follows from definability. Local stabilization of analytic ideals does not give a global uniform order on a noncompact domain. Smoothness without analyticity does not replace the hypothesis used.

In the one-dimensional case, a definable canonical choice for a nonempty set can be given explicitly. If the interior is empty, the minimum of the finite set is chosen. Otherwise the left component $(a,b)$ of the interior is taken: for finite endpoints, $(a+b)/2$ is chosen; for $b=+\infty$ and finite $a$ --- $a+1$; for $a=-\infty$ and finite $b$ --- $b-1$; for two infinite endpoints --- $0$. In the multidimensional case, the choice is repeated in projections and slices. This rule depends only on the set and is definable uniformly. Its application to the set of distinguishing inputs or pairs gives a canonical distinguishing example and not a single finite universal sample.

On a stretch of constant maximal rank of the terminal differentials in a single coordinate product, all the remaining differentials vanish on a connected slice of fixed observations $z$. Therefore all the terminal observations are constant on this slice. The description of the classes of broad alignment by the terminal map is complete only for invertible prefixes and a fixed terminal remainder. Local translations along the slice are admissible only in an open domain of the corresponding condition.

\subsection{Realization of the sufficient operator conditions}\label{p03a:realization}

In the following examples, the positional rules, the aggregation, and the composition are taken from Definitions~\ref{ltint:p00:f03}, \ref{ltint:p00:f04} and~\ref{ltint:p00:f05}; individual realizable invariants require the constructions given below.

\paragraph{Local collision.}\label{p03a:r1}
For the witness of Theorem~\ref{p03a:t4}, one scalar reading channel with the three indicated values and a free linear output map suffice. As a concrete profile, consider $E=\mathbb R^d$, $d\ge2$, with the normalization
\[
 N_\varepsilon(x)=\frac{x}{\sqrt{\|x\|^2/d+\varepsilon}},\qquad \varepsilon>0.
\]
Choose the states $a=0$, $b=e_1$, $c=e_2$ and the reading channel
\[
 \psi(x)=\operatorname{SiLU}(e_1^TN_\varepsilon(x))\, e_1^TN_\varepsilon(x).
\]
For $t_*=(1/d+\varepsilon)^{-1/2}>0$ we have $\psi(0)=\psi(e_2)=0$, $\psi(e_1)=t_*\operatorname{SiLU}(t_*)>0$. Positivity follows from $\operatorname{SiLU}(t)=t/(1+\exp(-t))$. A free output column allows us to choose $u=-e_1/\psi(e_1)$ or $u=0$. Such a channel is realized by one scalar SwiGLU channel with identical linear readings $e_1^T$ in both branches and the remaining channels switched off. In the described profile, the scalar branch has no biases, and the contributions of attention and of unused components of the computation are zero. In both instances, the parameters are fixed on all lengths. With fixed embeddings and an output reading independent of them, one can choose two rows of the output matrix $e_2^T$ and $0$. The ratio of the corresponding output probabilities on the states $0,e_2$ equals $1$ and $\exp(1)$, respectively (with an additional positive RMS normalization, in the second case $\exp(t_*)$). All maps in this profile are smooth, causal, and consistent across lengths. This example verifies the sufficient conditions of the theorem; it does not define the class of operators under study.

\paragraph{Controllability of relative potentials.}\label{p03a:r2}
Let a context limit $N\ge1$ be fixed. In Lemma~\ref{p03a:l4}, reachability of an open rectangle of positive potentials and the possibility of choosing a finite basis of head matrices simultaneously suffice. These conditions are not mandatory for a profile in which the required linear space is already generated by the available matrices. It suffices that the map of the relative feature $\ell\mapsto k_\ell$ into a finite-dimensional space $K$ admit a free linear reading $q\in K^*$ and that the values $k_0,\ldots,k_{N-1}$ be linearly independent. Then the map
\[
 q\longmapsto (q(k_0),\ldots,q(k_{N-1}))
\]
is surjective. If the image of each positive potential $\rho_\ell(s_\ell)$ contains a nonempty open interval, all tuples from the product of such intervals are reachable. Compatibility with the causal mask, independence of the scores from the content, absence of dependence of the parameters on the length, and an independent choice of heads are required.

For example, for relative RoPE rotation with at least $N$ two-dimensional planes and pairwise distinct $z_j=\exp(i\omega_j)$, one can fix a key with the component $(1,0)$ in each plane. The relative features have the form
\[
 k_\ell=(\cos(\ell\omega_1),\sin(\ell\omega_1),\ldots,
          \cos(\ell\omega_N),\sin(\ell\omega_N)).
\]
If $\sum_{\ell=0}^{N-1}\lambda_\ell k_\ell=0$, then the polynomial $\sum_\ell\lambda_\ell z^\ell$ vanishes at $N$ distinct points $z_j$. Its degree does not exceed $N-1$, hence all $\lambda_\ell$ are zero. Independence of the lag features is proved. With admissible constant queries and keys, the positive potential $\exp(s)$, and the full causal mask, any positive tuple $a$ is attained. In this profile, the constant queries and keys are given by the permitted biases, so normalization of the input does not affect them. A fixed scale of the score does not change the rank, and a change of sign of the relative rotation changes only the sign of the sine components. For a smooth profile, the regularity of the operators is verified separately; the existence of a finite basis does not require a smooth choice of parameters for a given set of potentials.

By Lemma~\ref{p03a:l4}, one can choose in advance $H=1+N(N-1)/2$ heads. In the usual scheme of combining heads with the same width of queries, keys, and values, it suffices that the width of each head be at least $2N$ and the total width be $d=H d_{\mathrm{head}}$; the common reading vector is packed into $r\le d_{\mathrm{head}}$ coordinates of each head. If the width of the values differs from the width of the keys, the number of available reading coordinates is bounded precisely by the width of the values. The output blocks are chosen independently; the mixing weights are fixed once, and the output blocks are changed in accordance with the required coefficients. Completeness refers to the space of coefficients with a common reading interface and not to arbitrary full-rank blocks on the whole residual space with a smaller reading width. For $N=3$ we obtain $H=4$, $d_{\mathrm{head}}\ge6$, $d\ge24$. This is one sufficient resource, not a minimal universal threshold. For a bounded mask, linked parameters, impossibility of constant reading, or insufficient rank of the features, the reachable space of coefficients must be determined separately.

\paragraph{Nonlinear shift.}\label{p03a:r3}
In the described profile, set $N=3$, $k=2$, $r=1$, $V=e_1^T$, use $N_\varepsilon$ before the reading operator with unit scale and zero bias, and also independent output maps of the two blocks. The contributions of the remaining operators, including the FFN outputs, are zero. For the embeddings $0,e_1,2e_1$ and the output direction $e_2$ we obtain
\[
 f(t)=\frac{t}{\sqrt{t^2/d+\varepsilon}}.
\]
Here $f(0)=0$ and $f(2)<2f(1)$, since $4/d+\varepsilon>1/d+\varepsilon$. Consequently, the condition of Corollary~\ref{p03a:c2} holds. On the full space, for full row rank of $V$, the derivative $(V N_\varepsilon)'(0)=\varepsilon^{-1/2}V$ is surjective. Local openness of the reading follows from the submersion theorem, which ensures faithfulness of the action for independent references. On a finite set of texts, faithfulness is not assumed. For an orthogonal map $C$, we have $N_\varepsilon(Cx)=CN_\varepsilon(x)$; for additional scales, biases, or linked parameters, a separate check of covariance is necessary. Shared linked parameters, fixed boundaries, and joint use of matrices may narrow the admissible action.

\paragraph{Reader of bounded rank.}\label{p03a:r4}
In the same profile, let the embeddings $0,e_1,\ldots,e_d$ be fixed. The matrix of reference differences of the normalized state equals $t_*I_d$, where $t_*>0$. The readers $V_1=e_1^T/t_*$, $V_2=e_2^T/t_*$ give the rows $e_1^T,e_2^T$ on the probes. The choices of outputs $B_{32}=e_1$, $0$, $e_2$ form the three tables of Theorem~\ref{p03a:t6}. Each correction is compensated by the next block on the entire common domain. The zero output is compatible with both readers. The matrix of reference differences has full column rank. Equality of the terminal computation under compensation refers to all inputs of the common domain and not only to the chosen probes. A single common linear or affine map that fixes all these references is the identity. The nontriviality of the restriction refers to one admissible reading and not to compositions of an arbitrary number of readings.

\paragraph{Linear cross-positional action.}\label{p03a:r5}
Suppose that the effective reading is linear, a causal mixer $T$ with a nonzero strictly lower entry is available, and free nonzero $u,v$ satisfy $v^Tu=0$. Then for $A=T\otimes uv^T$ we have $A^2=0$. Therefore the $I+tA$ form an invertible additive group, and two consecutive blocks with parameters $t,-t$ give the identity external map. In particular, zero scores of queries and keys with a full mask give $T_{ij}=1/i$ for $j\le i$. In this special profile, one head with linear reading in the direction $v$ and output in the direction $u$, zero FFN outputs, and an identity effective normalizing operator are used; nontrivial cross-positional mixing arises in the presence of at least two positions. Such an example requires admissibility of effective linearity of the reading: the mandatory nonlinear normalization does not allow it to be transferred without verification. In the presence of free linear slots on the full space of the sequence, the map $C$ is compensated by the replacements $W'=CW$ and $R'=RC^{-1}$. An ordinary position-wise map is not automatically such a slot.

\paragraph{Singular smooth example.}\label{p03a:r6}
For the example of Section~\ref{p03a:rank}, a one-dimensional residual map suffices:
\[
 H(x)=x-\frac{\sqrt\varepsilon\,x}{\sqrt{x^2+\varepsilon}},
 \qquad \varepsilon>0.
\]
It is realized by a free linear output of the normalized reading. We have $H(0)=H'(0)=0$, $H'(x)>0$ for $x\ne0$, and boundedness of $H(x)-x$. The leading term at zero has degree three and coefficient $1/(2\varepsilon)$. Therefore $H$ is an analytic homeomorphism, but its inverse map is not differentiable at zero. The map $H\circ H$ has a leading term of degree nine at zero. Thus the conditions of the example with the same fibers and ranks of derivatives but different local multiplicities are satisfiable.

\paragraph{Replacement of the realization.}\label{p03a:r7}
The local channel $\psi$ admits replacement by any typed channel with $\psi(a)=\psi(c)=0$, $\psi(b)\ne0$ and the same free output. The matrices $A^h$ may be replaced by any family with the required linear span of coefficients. The positional operator admits replacement by any lag interface with a surjective score map, and the potential --- by any positive potential with the required open interval of the image. The local reading map must satisfy the corresponding condition at three points or the condition of separability of references. A one-dimensional reader may be any permitted reader of this rank. In the linear example, an admissible causal cross-positional operator with zero square suffices. Under these substitutions, the general proofs do not change. If a specific profile does not satisfy the corresponding contract, the general functional theorem remains valid, but the realization of the example does not follow.

\subsection{Proof of the classifiability theorem}\label{p03a:centralproof}

To verify the elementary contracts of residual addition and normalization, we use Propositions~\ref{ltint:p00:src:a08:prop:residual}, \ref{ltint:p00:src:a08:prop:rms} and~\ref{ltint:p00:src:a08:prop:ln}. The central conclusion on the completeness of the classification refers already to the whole marked diagram.

The proof of Theorem~\ref{p03a:t14} proceeds in four steps: rigidity of the residual map, reduction of the internal vertices, a criterion for a compact and orthogonal stabilizer, and an embedding of the problem about a pair of matrices.

\subsubsection{Rigidity}
Let a recoding be given by affine maps $x\mapsto A_\ell x+b_\ell$ of the residual boundaries, linear maps of the outputs of writers and blocks, and linear maps $B$ of the outputs of normalizations. Preservation of the addition $x_{\ell+1}=x_\ell+u_\ell$ on independent arguments gives, by Proposition~\ref{p03a:p5}, equality of the linear parts of the maps of $x_\ell$, $u_\ell$, $x_{\ell+1}$ and $b_{\ell+1}=b_\ell$, since the map of the block output is linear. Addition of the outputs of the writers inside a block gives the same for the maps of the individual writers. Consequently, all these linear parts are equal to one map $A$, and all the shifts to one vector $b$. At the input of a normalization node, preservation of the arrow $\nu$ means
\[
\nu(Ax+b)=B\nu(x)\quad\text{for all }x\in E.
\]
By the contract (N1), $\nu(0)=0$. Substituting $x=-A^{-1}b$ gives $B\nu(x)=0$, whence $\nu(x)=0$, $x=0$, and $b=0$. Then $\nu\circ A=B\circ\nu$, and by the contract (N2), $B=A$, that is, $A\in\operatorname{St}(\nu)$.

Conversely, for $A\in\operatorname{St}(\nu)$, set all residual maps and the maps of the outputs of writers and normalizations equal to $A$, the gauges identity, $\sigma=\mathrm{id}$, and transfer the arrows:
\[
R_k\mapsto R_kA^{-1},\quad W_k\mapsto AW_k,\quad P_k\mapsto P_kA^{-1},\quad Q_k\mapsto Q_kA^{-1},\quad v\mapsto Av,\quad c\mapsto cA^{-1}
\]
for the marked vectors $v$ and covectors $c$. All squares commute, where the square of the normalization node commutes by virtue of $\nu A=A\nu$.

\subsubsection{Reduction of the internal vertices}
For a fixed residual map $A$, the gauges of different vertices are chosen independently, so the alignment reduces to individual vertices.

\begin{lemma}[Reduction of vertices]\label{p03a:l8}
The transport vertices $(R_k,W_k)$ and $(R'_k,W'_k)$ are aligned by some gauge $C_k$, that is, $R'_k=C_kR_kA^{-1}$ and $W'_k=AW_kC_k^{-1}$, if and only if
\[
\ker R'_k=A\ker R_k,\qquad\operatorname{im}W'_k=A\operatorname{im}W_k,\qquad W'_kR'_k=AW_kR_kA^{-1}.
\]
The pair vertices $(P_k,Q_k)$ and $(P'_k,Q'_k)$ are aligned by some gauge, that is, $P'_k=C_kP_kA^{-1}$ and $Q'_k=C_k^{-\top}Q_kA^{-1}$, if and only if
\[
\ker P'_k=A\ker P_k,\qquad\ker Q'_k=A\ker Q_k,\qquad P'^{\top}_kQ'_k=A^{-\top}P_k^{\top}Q_kA^{-1}.
\]
\end{lemma}
\begin{proof}
Replacing $(R_k,W_k)$ by $(R_kA^{-1},AW_k)$ and the analogous replacement for a pair vertex reduce the statement to the case $A=I$. For a transport vertex, apply Theorem~\ref{p03a:t8} with the trivial flag to the table $V=R_k:E\to F_k$ and the reader $W_k:F_k\to E$. The action of the gauge $(V,W_k)\mapsto(C_kV,W_kC_k^{-1})$ coincides with the action of the theorem, and its complete invariant equals
\[
(\ker R_k,\ \operatorname{im}W_k,\ W_kR_k).
\]
For a pair vertex, set $V=P_k$ and take the reader $Q_k^{\top}:F_k\to E$. The action $(P_k,Q_k)\mapsto(C_kP_k,C_k^{-\top}Q_k)$ carries this pair to $(C_kV,Q_k^{\top}C_k^{-1})$, and Theorem~\ref{p03a:t8} gives the complete invariant
\[
(\ker P_k,\ \operatorname{im}Q_k^{\top},\ Q_k^{\top}P_k).
\] Here $\operatorname{im}Q_k^{\top}$ --- the annihilator of $\ker Q_k$, and $Q_k^{\top}P_k=(P_k^{\top}Q_k)^{\top}$.
\end{proof}

The internal operations of the vertices commute with the gauges, so after the readers and writers are transferred, the entire computation is transferred. Consequently, $\mathcal G$ and $\mathcal G'$ are aligned if and only if there exist $A\in\operatorname{St}(\nu)$ and $\sigma\in\mathfrak S$ for which the scalar tables of $\mathcal G$ and $\sigma\mathcal G'$ coincide, the marked data of $\sigma\mathcal G'$ are obtained from the data of $\mathcal G$ by the action of $A$, and for each vertex the conditions of Lemma~\ref{p03a:l8} hold.

\subsubsection{Compact and orthogonal stabilizer}
If the group $K=\operatorname{St}(\nu)$ is compact, averaging an arbitrary scalar product over the Haar measure gives a $K$-invariant scalar product. In an orthonormal basis for it, $K\subseteq O(d)$ and $A^{-\top}=A$ for $A\in K$. Then the conditions of Lemma~\ref{p03a:l8} are equivalent to conjugation $X\mapsto AXA^{\top}$ of the compositions $W_kR_k$, $P_k^{\top}Q_k$ and of the orthogonal projectors onto kernels and images, since $\operatorname{pr}_{AS}=A\operatorname{pr}_SA^{\top}$ and an orthogonal projector determines the subspace. The marked vectors and covectors transform by the rule $v\mapsto Av$. Therefore alignment of the diagrams is equivalent to the following: for some $\sigma\in\mathfrak S$, the points $z(\mathcal G)$ and $z(\sigma\mathcal G')$, composed of the family $\mathcal F$ and the vectors $v_a$, lie on one orbit of the linear action of $K$, and the scalar tables coincide.

The orbits of a compact group are compact. For two distinct orbits, there exists a continuous function equal to zero on one and to one on the other. By the Stone--Weierstrass theorem, it can be uniformly approximated by a polynomial with accuracy $1/3$ on a ball containing both orbits. Averaging this polynomial over the Haar measure gives a $K$-invariant polynomial of the same degree, since the action is linear; its values differ from zero and one on the corresponding orbits by no more than $1/3$. Consequently, invariant polynomials separate the orbits. The finite group $\mathfrak S$ is accounted for by enumeration.

Now let $K=O(d)$. If $A$ aligns the diagrams, then $AXA^{\top}=X'$ for all elements of the families, in particular $Av_av_b^{\top}A^{\top}=v'_av'^{\top}_b$. Conversely, let an orthogonal $A$ conjugate the family $\mathcal F(\mathcal G)$ into $\mathcal F(\sigma\mathcal G')$. The diagonal equalities $Av_av_a^{\top}A^{\top}=v'_av'^{\top}_a$ give $Av_a=\varepsilon_av'_a$ with $\varepsilon_a=\pm1$, and the cross equalities show that the sign $\varepsilon$ is common for all nonzero $v_a$. The map $\varepsilon A$ is orthogonal, conjugates the family in the same way, and carries each $v_a$ to $v'_a$; by Lemma~\ref{p03a:l8}, it aligns the diagrams. The existence of an orthogonal $A$ conjugating the family is equivalent to the coincidence of the traces of all words of length at most $L(d)$ in the family and the transposed matrices: this is proved in the second item of the proof of Theorem~\ref{p03a:t7}, through the criterion of Jing, a real intertwiner, its polar part, and the estimates of the length of the generated algebra by Shitov and Sprung.

\subsubsection{Full linear group}
Let $\operatorname{St}(\nu)=GL(d)$, $E=\mathbb R^m\oplus S$ with $S=\mathbb R^{d-m}$, and let $(X,Y)$ be a pair of matrices of order $m$. We construct a diagram $\mathcal G(X,Y)$. The marked data are zero, the scalar tables are fixed, and all vertices except $k_1,k_2$ are zero. The reader $R_{k_1}$ has kernel $S$ and rank $m$, the writer $W_{k_1}$ is zero on the complement to $\operatorname{im}R_{k_1}$ and is chosen so that $W_{k_1}R_{k_1}=X\oplus0$; the vertex $k_2$ is constructed in the same way from the matrix $Y$. The reduced data of the vertex $k_1$ equal $(S,\operatorname{im}(X\oplus0),X\oplus0)$, and those of the vertex $k_2$ equal $(S,\operatorname{im}(Y\oplus0),Y\oplus0)$, while for the zero transport and pair vertices the kernels equal $E$, the images are zero, and the compositions are zero.

The permutation $\sigma$ acts within a block. If it carried $k_1$ to a zero vertex, Lemma~\ref{p03a:l8} would require $AS=E$, which is impossible for $m\ge1$, since $\dim S<d$. Therefore $\sigma$ preserves $k_1$ and $k_2$ and permutes only zero vertices. By Lemma~\ref{p03a:l8}, the diagrams $\mathcal G(X,Y)$ and $\mathcal G(X',Y')$ are aligned if and only if there exists $A\in GL(d)$ with
\[
AS=S,\quad A(X\oplus0)=(X'\oplus0)A,\quad A(Y\oplus0)=(Y'\oplus0)A
\]
and the corresponding equalities of images. If $X'=TXT^{-1}$ and $Y'=TYT^{-1}$, then $A=T\oplus I$ works. Conversely, from $AS=S$ follows the block form
\[
A=\begin{pmatrix}A_{11}&0\\A_{21}&A_{22}\end{pmatrix}
\]
with invertible $A_{11}$. The upper left block of the equality $A(X\oplus0)=(X'\oplus0)A$ gives $A_{11}X=X'A_{11}$, and similarly $A_{11}Y=Y'A_{11}$. Therefore the pairs are simultaneously similar.

Let $m\ge2$ and let $J$ be a nilpotent Jordan block of order two, padded with zeros to order $m$. For $D_t=\operatorname{diag}(t,1,\ldots,1)$ we have $D_tJD_t^{-1}=tJ$, hence the diagrams $\mathcal G(tJ,0)$ for $t\ne0$ lie on the orbit of $\mathcal G(J,0)$. For $W_{k_1}(t)=tW_{k_1}(1)$ they converge to $\mathcal G(0,0)$, which lies on a different orbit, since $J$ is not similar to zero. By Lemma~\ref{p03a:t9}, a continuous invariant with values in a Hausdorff space does not distinguish these orbits.

\subsection{Limits of machine verification}\label{p03a:formal}

The formal verification in Lean refers to explicitly given mathematical objects and conditions and not to an arbitrary instance of a trained transformer. All theorems, lemmas, propositions, and corollaries of Chapter~\ref{p03a:chapter} and of this appendix are formalized, except Proposition~\ref{p03a:p3}, which belongs to known mathematics and is proved in the text.

Published results of other authors that are absent from the library Mathlib enter the formal statements as explicit hypotheses. In Theorem~\ref{p03a:t7} these are the criterion of simultaneous orthogonal similarity \cite[Corollary~2.3]{p03-jing2015} and the bounds on the length of words used in its proof. In Propositions~\ref{p03a:p8} and~\ref{p03a:p9} this is Brouwer's fixed-point theorem.

A formal criterion of the coefficient space does not replace a verification of realizability of its basis in an architecture. Smooth and analytic conditions, conditions of actual reading, completeness of live boundaries (Definition~\ref{ltint:p00:boundary}), and compatibility of parameters enter the theorems as premises, and for a specific transformer they must be verified separately. The formal verification does not establish maximality of the group of physical transformations, typicality of the special example, or the presence of a semantic structure.

\subsection{Proof of the joint channel-positional classification}
\label{p03a:joint-channel-position-proof}

\begin{proof}[Proof of Theorem~\ref{p03a:t7}]
The first item. Necessity follows from the invariance of the prefix hulls with respect to $T$. When the right-hand side holds, apply the completeness of the scalar flag to $(I_m\otimes C)M$ and $M'$; we obtain one invertible $T$.

The second item. For an orthogonal $C$, the projector onto $(I_m\otimes C)\mathcal L_i(M)$ equals $(I_m\otimes C)P_i(I_m\otimes C)^{\top}$, so the condition of the first item is equivalent to simultaneous orthogonal similarity $CP_i^{ab}C^{\top}=P_i'^{ab}$ of all blocks. By the criterion of simultaneous orthogonal similarity of Jing \cite[Corollary~2.3]{p03-jing2015}, which develops the criteria of Specht and Wiegmann, this similarity exists if and only if the traces of all words in the family, closed under transposition, coincide. The criterion gives a complex intertwiner $U=P+iQ$. The polynomial $\det(P+tQ)$ is not identically zero, since it is nonzero at $t=i$; therefore there is a real $t$ with invertible $S=P+tQ$. The matrix $S$ satisfies all the real intertwiner equations, including the equations for the transposed matrices, $S^{\top}S$ commutes with the family, and the orthogonal part $S(S^{\top}S)^{-1/2}$ preserves these equations.

It remains to prove the bound on the length. Consider the block-diagonal pairs $\operatorname{diag}(X,X')$ of corresponding elements of the two families. They lie in the algebra of matrices of order $2d$, and the difference of traces $\operatorname{tr}X-\operatorname{tr}X'$ is a linear functional on the algebra they generate. Its dimension is at most $2d^2$, and the hull of words of length at most $k$ grows strictly until it stabilizes; this gives $2d^2-1$. By the theorem of Shitov \cite{p03-shitov2019}, words of length at most $2n\log_2n+4n$ in any set of matrices of order $n$ generate the whole algebra of this set; for $n=2d$ we obtain the second estimate. For the same generated algebra, shorter bounds are established by Sprung \cite[Theorem~A and Theorem~2.6]{p03-sprung2026}; substituting them for $n=2d$ gives the remaining terms of the minimum. All these estimates refer to the algebra generated by the given family and not only to the case in which it coincides with the whole matrix algebra. A functional that vanishes on the generating words is zero on the whole algebra. In the presence of references, equality of the diagonal and cross products $e_ae_b^{\top}$ fixes all references up to a common sign, and the common sign of the map is corrected without changing the similarities.
\end{proof}

\section{Substantive classification of operational factors}\label{p03b:operator-matrix}

The general operator contracts are taken from Definitions~\ref{ltint:p00:f01}, \ref{ltint:p00:f03}, \ref{ltint:p00:f04}, \ref{ltint:p00:f05} and~\ref{ltint:p00:f06}. For derivatives and finite changes we use Theorems~\ref{ltint:p00:f08}, \ref{ltint:p00:f09} and~\ref{ltint:p00:f10}, and for consistent interventions Definition~\ref{ltint:p00:f12}. Below, the conditions of equality and distinguishability of actual responses are applied to them.
This appendix presents the laws for all twelve families of invariants of Chapter~\ref{p03a:chapter} in accordance with the operator contracts of Proposition~\ref{p03b:b2-4}. Tables~\ref{pci:tab:operator-matrix-1} and~\ref{pci:tab:operator-matrix-2} summarize these laws in the main text of Chapter~\ref{p03b:chapter}. Their technical foundations and refinements follow.

\subsection{Laws of the rows of the matrix}

\paragraph{1. Channel transformations.} A complete linear or affine channel classifier of a table is determined by its hulls at fixed labels, and not by a single vector taken separately. An affine map changes these hulls according to contract A. Equality of the output hulls does not guarantee preservation of the complete information about the original hull. On the full free space, the quadratic criterion and the kernel saturation of Theorem~\ref{p03b:b2-3} determine all accessible invariant forms and functions. For an orthogonal action the Gram matrix is used, for a conformal one the normalized Gram matrix with a separate zero case, and for discrete sign and permutation actions an orbit test. For nonlinearities and multi-argument maps, the actual pairs of the corresponding contract are required. Equality of normalized attention scores does not mean equality of the transmitted values; exact equality of the output is given by \eqref{p03b:eq-attention}.

\paragraph{2. Scalar-positional transformations.} Complete vector-valued hulls of prefixes are used. Contract P gives the exact change of each hull and of its rank. Pointwise maps that are identical across positions are consistent with the prefix interfaces, but need not transfer the hulls linearly. For fixed scalar attention weights and a common linear value map, P is applied after this map; for variable addressing, H is applied to all rows of the prefix. A sum may merge positional functions, while a concatenation preserves the joint signature. A mixing that is inconsistent with truncation does not preserve the given fixed prefix flag.

\paragraph{3. Block-causal transformations.} For each complete prefix its $L_i,M_i,\mathcal A_i$ are used. For the observation $R_i$, the exactly accessible part of any class $V_i$ equals $V_i\cap\mathcal A(R_i)$; its dimension is computed by Theorem~\ref{p03b:b1-2}. Under A and P, explicit matrices give the prefix deficits. An affine complete prefix transition preserves the inclusion of affine hulls, and an arbitrary complete deterministic transition preserves the inclusion of complete algebras. Under an invertible lower-triangular mixing with preserved marking, the linear and affine flags are unchanged. Under a noninvertible transition, the accessibility of the classifier of each prefix is checked on its actual collisions. All components of the marked triple $(V^{-1}F_i,RF_i,RV)$ of the preceding chapter are transferred jointly, and not only its ranks or the reader.

\paragraph{4. Joint channel-positional transformations.} The joint group is determined by the entire system of admissible consistencies, including common slots. Equivalence of two diagrams requires a single transporter satisfying all the equations $C_yF=F'C_x$ on the declared domains. For a linear branch this is the system $C_yA_e=A'_eC_x$ with invertible maps. Under an orthogonal marked contract, the Gram matrices and the traces of words are preserved under the completeness hypotheses of the preceding chapter. If the relation $E_R$ is stable under the joint group, the orbit law applies. Nonemptiness of the individual sets of transporters does not guarantee nonemptiness of their intersection.

\paragraph{5. Full sequence space.} The entire sequence is treated as a single vector together with the marked flag, if it is transferred. Under a block-orthogonal contract by gradations, the quadratic criterion is applied to the separate and the mixed forms. For isometries on the attained gradations that are consistent with the actual readers, their Gram matrices and sizes are preserved. Without consistency of the gradations there is no such conclusion. Mixing of the entire sequence is not identical to a block-causal transformation with a fixed prefix.

\paragraph{6. Interlayer structures.} Let $W=U+V$, where $U$ is the declared denominator and $V$ is the new class under consideration. The classes in $W/U$ that have a representative accessible through $R$ form
\[
 ((W\cap\mathcal A(R))+U)/U.
\]
Their dimension equals $\dim(W\cap\mathcal A(R))-\dim(U\cap\mathcal A(R))$. This is the rank theorem for the restriction of the quotient map. For a class that already has an accessible representative, all representatives are accessible if and only if $U\subseteq\mathcal A(R)$. The separate criterion for the kernel of a linear relative transition $W/U\to E(W)/E(U)$ has the form $((W\cap\ker E)+U)/U$. It is not identical to the criterion for the existence of an accessible representative. For A, P and fixed weights of H, the map $E$ is determined by the actual linear read. For the remaining contracts, the actual equality relation is used, without introducing an artificial linear reader. Consistency of interlayer arrows requires the entire system of consistency equations.

\paragraph{7. Normalization and shifts.} The space $S$ belongs to the joint admissible shifts. The linear invariants accessible through A form $S^\perp\cap\operatorname{row}A$. For the full space and a translation action, the common factor equals $V/(S+\ker A)$: the closure of the joined relations corresponds to the sum of subspaces. Under N, one first uses the quotient by the centering kernel, and then the fibers of the radial or another actual map. In H, the internal address factor is given by the logarithms of ratios of weights on a fixed mask; linear contrasts of the logarithms have coefficient sum zero. An external read may lose these distinctions. For the other contracts, compatibility of shifts is checked by the actual output action; there is no universal equivariance.

\paragraph{8. Nonlinear compensation.} On the attained domains, equality of the relations of two observations determines a unique bijection of their results. It does not prove the existence of an ambient homeomorphism or of a lift to admissible parameters. Consistency of nonlinear stages is given by the equation $g_{\mathrm{out}}F=F'g_{\mathrm{in}}$; injective stages do not lose the complete information algebra, but may change the affine class (for example, $x\mapsto x^3$ on four distinct labels). For bounded linear classes, a separate consistency of the denominator and of the representable class is required. A change of notation is not automatically a symmetry of a fixed instance.

\paragraph{9. Actual reading interfaces.} Addressing, transmitted values, aggregation and output are different observations. The joint map is given by the intersection of the relations. In A the rows and kernels of the actual matrix are used, in P the block kernels, in N and F the separate stages, in B the tensor criterion. In H all stages and possible compensations of the heads are taken into account; in S a separate argument is guaranteed to be preserved when the other arguments are fixed, and in C a specific finite computation is observed. An arbitrary external probe decoder replaces none of these ports.

\paragraph{10. Tied parameters and fixed features.} Common physical slots must be preserved. On the full affine space of admissible parameters $Tp=t$, the directions invisible to a linear observation $A$ form $\ker T\cap\ker A$, and the visible linear functions, up to restriction, form $(\operatorname{row}A+\operatorname{row}T)/\operatorname{row}T$. This follows from the restriction of the map to $\ker T$ and the corresponding annihilator. For nonlinear constraints, the actual admissible pairs are compared. With common key and value slots in H, they are joined before the kernel is computed; a degenerate output map does not allow addressing to be declared accessible from the final result. For fixed $\theta$, a constant feature does not distinguish labels.

\paragraph{11. Infinitesimal and finite transformations.} Under a $C^1$ contract, the local linear selection of covectors is given by the rows of the actual derivative restricted to the admissible tangent space. For A and P this is $A$, for N it is $D\nu P$, for F it is $A_{\mathrm{out}}D\varphi A_{\mathrm{in}}$, and for B it is $B(\delta u,v)+B(u,\delta v)$. For H with fixed output maps and bias:
\[
 \delta R_c=\sum_h O_{ch}
   \frac{\delta N_h D_h-N_h\delta D_h}{D_h^2},
\]
\[
 \delta N_h=\sum_j(\delta w_{hj}v_{hj}+w_{hj}\delta v_{hj}),
 \qquad \delta D_h=\sum_j\delta w_{hj}.
\]
If the output parameters vary, their derivatives are added. For a sum the derivatives add, for a residual connection we obtain $\operatorname{id}+DH$, and for a composition the product of the derivatives over the complete live boundary (Definition~\ref{ltint:p00:boundary}). These formulas follow from the rules of differentiation on the declared types. Tangent classifiers belong to a separate domain of directions; finite equivalence is determined by the original pairs. A zero derivative at a point is not a finite symmetry.

\paragraph{12. Topology and the external result.} If $F:X\to F(X)$ is a quotient map in the given topologies, a continuous function descends continuously through $F$ if and only if it is constant on its fibers. This is the definition of the quotient topology. For smooth descent, local smooth sections suffice; mutual regularity requires a consistent contract of both maps. Examples of sufficient conditions: a finite-dimensional surjective linear map onto the full image, a continuous surjection from a compact space onto a Hausdorff space, radial normalization on a nonzero domain with a corresponding section, a composition of quotient maps with consistent intermediate topologies. On finite labels, an exact information factorization does not establish ambient smoothness. The complete external result may merge different internal diagrams.

Thus each column establishes the equality relation of the actual result, and each row takes into account the structure of the original classifier and its marking. The common orbit or information factor and the bounded functional classes are computed on these data. This is not a requirement that all the specialized contracts hold for a single instance of the model.
\subsection{Stabilizers of scalar types and proofs of the character laws}\label{p03b:character-proofs}

Let a finite group act by homeomorphisms of a real interval. An increasing element of finite order is the identity: if it strictly shifts some point, the sequence of its iterates is strictly monotone and does not return to the start. The sign of monotonicity is a homomorphism to $\{-1,1\}$; its kernel acts as the identity. Consequently every orbit has at most two points. This statement does not extend to an action given only on a finite table, or to a permutation of scalar ports.

For $G=\{-1,1\}^n$ a one-point type corresponds to the trivial character, and a two-point type to the kernel of the unique nontrivial character $\xi_I$. Two atomic inputs with indices $I,J$ admit at an atomic output only $\varnothing,I,J,I\triangle J$: the common annihilator of the inputs must annihilate the output, so the output character belongs to their linear span over $\mathbb F_2$. For distinct nontrivial $I,J$ the joint domain has four points; the output $I\triangle J$ depends essentially on both arguments and strictly merges pairs.

We prove Theorem~\ref{p03b:b3-6}. The projector identities follow from the orthogonality of characters of a finite abelian group: expanding the double sum $P_IP_J$, we change the variable and use
\[
 \frac{1}{|G|}\sum_g \xi_I(g)\xi_J(g)=\delta_{IJ}.
\]
The sum of all characters equals $|G|$ at the identity and zero otherwise, which gives the resolution of the identity. A change of variable in $\rho(g)P_I$ gives the eigencharacter. The remaining decomposition identities and the transfer of projectors follow by substitution.

Fixed linear maps act on the coefficients of the decomposition; the constant of an affine map has only the trivial index. A sum and a concatenation introduce no new nontrivial characters. For invariant arguments of the potential, the weights are constant on an orbit, so the normalized aggregate is one and the same linear combination of the transmitted tables. Removal of the projector components commutes with the representation; applying a consistent continuation preserves equivariance. This argument requires it also on the modified states.

For a pointwise map we decompose the channels into orbits. Since the group is abelian, the stabilizer $H_O$ fixes the entire orbit $O$; the admissible input indices $A_O$ lie in its annihilator of dimension $r_O$. Put $K=\bigcap_{I\in A_O}\ker\xi_I$. Each element of $K$ fixes the input table of the block and, consequently, its output under a pointwise map. If the output index $J$ does not belong to $\operatorname{span}_{\mathbb F_2}A_O$, there exists an element of $K$ on which $\xi_J=-1$, so the corresponding coefficient is zero. The dimension of the hull does not exceed $r_O$, which gives an estimate of the order. In particular, $r_O\leq\lfloor\log_2(\text{number of channels})\rfloor$; a sharper bound is determined by the specific orbit. For $r_O=0$ only the constant remains.

For a bilinear map we substitute the decompositions of the two arguments and use $\xi_I\xi_K=\xi_{I\triangle K}$. We obtain the stated convolution of coefficients and the estimate $|I\triangle K|\leq |I|+|K|$. For a general equivariant node, the same argument with the common annihilator of all input indices bounds the support without using the permutation contract. This completes the proof.

\subsection{Order filtration and metric criteria for coordinate supports}\label{p03b:order-proofs}
For two functions of the coordinates $S,T$, the product depends only on $S\cup T$. This proves the multiplicativity of the filtration of Theorem~\ref{p03b:b4-2}. In the relative quotient, the class $w+U$ has a representative from $F_{\leq k}$ if and only if $w\in W\cap(U+F_{\leq k})$. The inclusions and the dimension formula follow directly.

On the full product, denote by $E_i$ the averaging over the coordinate $i$ with respect to the product measure. These maps are commuting orthogonal projectors. Put
\[
 P_S=\prod_{i\in S}(\operatorname{id}-E_i)
       \prod_{i\notin S}E_i.
\]
Expanding the product $\prod_i[(\operatorname{id}-E_i)+E_i]$ gives $\sum_SP_S=\operatorname{id}$. For distinct $S,T$ the product $P_SP_T$ contains the factor $E_i(\operatorname{id}-E_i)=0$. Therefore the images of the projectors form an orthogonal direct sum. A tensor basis consisting of the constant and the centered complement for each coordinate gives $\dim\mathcal H_S=\prod_{i\in S}(|X_i|-1)$. The space $F_S$ decomposes into the sum of $\mathcal H_T$ over $T\subseteq S$, whence all the statements on the filtration and the grading follow. The canonical inclusions of $F_S$ into the quotient $F_{\leq k}/F_{\leq k-1}$ give the stated isomorphism; the choice of orthogonal representatives depends on the measure, but the algebraic quotient itself does not.

\paragraph{Metric criteria.} Let $\mathcal H$ be finite-dimensional and equipped with an inner product, and let the original decomposition be orthogonal. The quotient by $U$ is representable through $Q=\operatorname{id}-P_U$, so that $K_S=Q\mathcal H_S\subseteq U^\perp$. On $U^\perp$ we have
\[
 \sum_S P_{K_S}\ \geq\operatorname{id}.
\]
Indeed, $QP_{\mathcal H_S}Q$ is positive, does not exceed the identity and has its image in $K_S$, whence $QP_{\mathcal H_S}Q\leq P_{K_S}$. Summation gives $Q$, that is, the identity on $U^\perp$. Consequently,
\[
 \operatorname{tr}\left(\sum_SP_{K_S}-\operatorname{id}\right)
  =\sum_S\dim K_S-\dim U^\perp.
\]
The right-hand side is the dimension of the kernel of the addition map from the direct sum of all $K_S$ to $U^\perp$. This dimension is a known characteristic of the redundancy of fusion frames (systems of subspaces): Ameli et al. \cite[Definition~1, formula~(2), Theorem~5]{p03b-ameli2024}. Here it is applied to the images of the components after factorization; the condition on the sum of projectors additionally follows from the original orthogonal decomposition. A zero global defect is equivalent to directness of the sum. A zero compression on a separate $B$ does not mean the absence of overlap outside $B$.

The compression $P_BP_KP_B|_B$ has its spectrum in $[0,1]$. Its eigenspace for the value $1$ equals $B\cap K$, since $\langle b,P_Kb\rangle=\|P_Kb\|^2$ attains $\|b\|^2$ exactly when $b\in K$. The rank of the compression equals the rank of $P_K|_B$, since the compression is $T^*T$ for $T=P_K|_B$. For orthogonal $K_S$ exhausting the ambient space, the sum of the compressions equals the identity. All the compressions are projectors if and only if $B$ decomposes into the sum of $B\cap K_S$: necessity follows from the unit eigenspaces and the sum, sufficiency from the decomposition.

\paragraph{Mixed coefficient and degree of approximation.} Let $u,v,w$ be independent uniform signs,
\[
 Z=z_0+pu+rv+q\,uv,\qquad B=b_0+bw.
\]
Denote by $\alpha$ and $\beta$ the coefficients of $uvw$ in the actual scalar responses $G(Z,B)$ and $G(Z-q\,uv,B)$. For a polynomial $P_2$ of degree at most two on both tables, the coefficient of the removed response is zero. After substitution its arguments are affine in the three signs; the reduction of squares does not produce a monomial of order three. Therefore
\[
 |\beta|\leq\sup|G-P_2|.
\]
For $q=0$ the same estimate holds for $\alpha$. For an affine $P_1$ even the natural coefficient of $uvw$ is zero, and $|\alpha|\leq\sup|G-P_1|$. If $M(z,B)$ is the mixed bilinear part of $P_2$, the natural coefficient equals $M(q,b)$: all pure parts and the other sign indices vanish upon averaging with $uvw$. Consequently,
\[
 |\alpha-M(q,b)|\leq\sup|G-P_2|.
\]
The suprema are taken over the corresponding declared tables; the estimate follows from the modulus of the averaged error. Taking the infimum over polynomials gives estimates through the best approximation error of the corresponding degree. This is a functional law without any assumption of trainedness.

\subsection{Identification of pairs of linear forms}\label{p03b:pencil-proof}
For independent $\alpha,\beta$ the map $v\mapsto(\alpha(v),\beta(v))$ is surjective. In these two coordinates $q=\alpha\beta$ has a symmetric matrix with zero diagonal and equal nonzero off-diagonal entries. Therefore its rank is two and its signature is $(1,1)$. Conversely, the diagonalization of an indefinite form of rank two gives $a^2-b^2=(a+b)(a-b)$ with independent covectors after absorbing positive scales. The uniqueness of the pair of lines follows from the uniqueness of factorization of real polynomials. The same argument applies to an exact homogeneous product of an arbitrary number of linear factors, with multiplicities taken into account, but not to a sum of products. A square of rank one has one repeated factor.

The relation to Theorem 4.1 of De Lathauwer \cite{p03b-delathauwer2008} is established directly. In a fixed basis let $u_j,v_j$ be the coefficient columns of the covectors $\alpha_j,\beta_j$. The symmetric matrix $H_l$ of the form $q_l$ admits the representation
\[
 H_l=\sum_j c_{lj}E_j^{(0)},\qquad
 E_j^{(0)}=[u_j,v_j][v_j/2,u_j/2]^\top .
\]
Each $E_j^{(0)}$ has rank two. Both joined column matrices have full column rank $2r$, and the profiles $c_j$ are nonzero and pairwise nonproportional. The tensor with matrix slices $H_l$ thereby satisfies the hypotheses of Theorem 4.1 for a decomposition into terms of rank $(2,2,1)$. By this known theorem, the matrices $E_j^{(0)}$ are determined up to nonzero scalings and permutations with a consistent change of the profiles. Each such matrix defines an indefinite quadratic form of rank two, and its linear factors are determined by the first part of our theorem. Thus the entire conclusion on the identification of pairs is obtained from a known result and an elementary factorization.

Below we give a specialized construction of a matrix pencil corresponding to the method of the cited theorem of De Lathauwer (and not an independent new proof of uniqueness of the block decomposition).

For the family of Theorem~\ref{p03b:b4-5} we choose a linear combination $q_0$ with coefficients $a_j\ne0$ for all pairs. This is possible outside a finite union of proper hyperplanes in the space of coefficients of the combination. Independence of all $2r$ covectors gives a surjection onto $\mathbb R^{2r}$. On the quotient by
\[
 K=\bigcap_j(\ker\alpha_j\cap\ker\beta_j)
\]
the form $q_0$ has $r$ nondegenerate two-dimensional blocks. Therefore $K$ is a computable radical of $q_0$ and the common radical of the family.

On $B/K$ denote the matrix of $q_0$ by $H_0$. We choose a second combination $q_1$ with coefficients $b_j$ such that the ratios $b_j/a_j$ are pairwise distinct. Each forbidden equality defines a proper hyperplane because of the nonproportionality of the profiles. Then $H_0^{-1}H_1$ acts as the scalar $b_j/a_j$ on each unknown two-dimensional block. Its $r$ eigenvalues are distinct and real; the corresponding two-dimensional subspaces and spectral projectors $E_j$ are determined by the pencil itself.

The restriction $q_0(E_j[v])=a_j\alpha_j(v)\beta_j(v)$ recovers the pair of lines by the first part. Any other model with the same hypotheses gives the same subspaces and lines, up to admissible permutations and scalings. For verifiability one uses the two-dimensional rank, the indefiniteness of the restrictions and the proportionality of the forms on each distinguished block. This proof does not assume numerical stability of the pencil and does not establish uniqueness of the physical graph.

\subsection{Additional metric estimates and the physical defect}\label{p03b:metric-proofs}

\paragraph{Extension of the set of probes.} Let $D_{\mathrm{old}}\subseteq D_{\mathrm{new}}$, $U_{\mathrm{new}}|_{D_{\mathrm{old}}}\subseteq U_{\mathrm{old}}$, and let $y$ be fixed. If $y_{\mathrm{old}}\notin U_{\mathrm{old}}$, then $y\notin U_{\mathrm{new}}$, since otherwise the restriction to the old domain gives a contradiction. For $\mu_{\mathrm{new}}=(1-\varepsilon)\mu_{\mathrm{old}}+\varepsilon\nu$ we have
\[
 \operatorname{dist}_{\mu_{\mathrm{new}}}(y,U_{\mathrm{new}})
 \geq\sqrt{1-\varepsilon}\,
   \operatorname{dist}_{\mu_{\mathrm{old}}}(y_{\mathrm{old}},U_{\mathrm{old}}).
\]
For each $u\in U_{\mathrm{new}}$ the old contribution to the squared residual gives this lower bound; taking the infimum completes the proof. The result does not apply to an arbitrarily redefined function $y$.

\paragraph{Change of the measure.} For a fixed finite dictionary $h$ denote $C=\mathbb E[Xh^\top]$, $G=\mathbb E[hh^\top]\geq\lambda\operatorname{id}$, $A=CG^{-1}$. For $\|\Delta C\|\leq c$, $\|\Delta G\|\leq g<\lambda$ the estimated map $\widehat A=(C+\Delta C)(G+\Delta G)^{-1}$ satisfies
\[
 \|\widehat A-A\|\leq\frac{c+\|A\|g}{\lambda-g}.
\]
This follows from $(\widehat A-A)(G+\Delta G)=\Delta C-A\Delta G$. If the dictionary itself changes, a separate consistency of it is required.

\paragraph{Moment of stable accessibility.} For a previously chosen $v\ne0$ and spaces $L_t$ put $d_t=\operatorname{dist}(v,L_t)/\|v\|$. For a threshold $\tau$, stable accessibility from the moment $s$ on is defined by the condition $d_t\leq\tau$ for all $t\geq s$. In the exact case the corresponding spaces $\bigcap_{t\geq s}L_t$ increase. For the range $0,\ldots,m$ the first moment of continuous subsequent presence equals
\[
 s=1+\max\{t:d_t>\tau\},
\]
where the maximum of the empty set is taken to be $-1$, provided that $d_m\leq\tau$. If this condition fails, there is no such moment in the range under consideration. For perturbed data
\[
 |\widehat d_t-d_t|
 \leq
 \left\|\frac{\widehat v}{\|\widehat v\|}-\frac v{\|v\|}\right\|
 +\|\widehat P_t-P_t\|.
\]
The inequality follows from the reverse triangle inequality and the projection onto the complement. A strict gap of all $d_t$ from the threshold preserves the index for a sufficiently small error. The presence of a function does not prove the physical transmission of its carrier.

\paragraph{Mixed response and within-class variability.} In the sign example of Appendix~\ref{p03b:order-proofs} with $I=uv$ we have $V=\|p\|^2+\|r\|^2$. For
\[
 H(z)=\tfrac12\big(G(z,B(+))-G(z,B(-))\big)
\]
with Lipschitz constant $L$ on the required removed pairs, the coefficient $\beta$ equals $\frac14\sum_{u,v}uvH(z_0+pu+rv)$. Grouping by one sign, we obtain $|\beta|\leq L\|p\|$ and $|\beta|\leq L\|r\|$. Therefore, by Theorem~\ref{p03b:b5-4},
\[
 |\beta_e|\leq L_e\sqrt{V_e/2}
 \leq \frac{L_e\sqrt{V_l/2}}{\prod_{j=e}^{l-1}m_j}.
\]
The constants must refer to the actual modified pairs. In a counterexample with recomputation of $uv$, the early coefficient equals one and the late one, after removal, equals zero. On $I$-pairs no positive $m$ exists.

\paragraph{Physical defect of projective removal.} Let $P$ be an orthogonal projector in the space of labeled functions, with image in $D_0^\perp$, where $1\in D_0$. Denote
\[
 T=\operatorname{id}-P,\qquad R=XT,\qquad Z=XP,\qquad X=R+Z.
\]
For a fixed actual columnwise operator $G$ define $\delta=\|G(R)-G(X)T\|$ in the consistent tensor $L^2$-norm of tables. Putting $\Delta=G(X)-G(R)$, we obtain the exact decomposition
\[
 G(R)-G(X)T=G(R)P-\Delta T,
\]
\[
 \delta^2=\|G(R)P\|^2+\|\Delta T\|^2.
\]
The second equality follows from the orthogonality of $P,T$ on labels. The first term describes the renewed formation of the removed direction, the second the change of the remaining functions; this is not an interpretation of the causal participation of a separate node.

For affine $G$ the defect is zero, since $P$ annihilates constants. For $G=\operatorname{id}+B$ the identity part cancels. Let $A$ be a fixed linear map and $\sup\|DG-A\|\leq\eta$ on the segments $x_0\to R(\omega)$ and $R(\omega)\to X(\omega)$. We write $G(x)=Ax+b+e(x)$ with $b=G(x_0)-Ax_0$. Then $e(x_0)=0$. The integral estimate gives
\[
 \|G(R)P\|\leq\eta\|R-x_0\|,\qquad
 \|\Delta T\|\leq\eta\|Z\|.
\]
In the first formula $x_0$ is repeated on all labels. Consequently,
\[
 \delta\leq\eta\sqrt{\|R-x_0\|^2+\|Z\|^2}.
\]
For $C^2$, an estimate of the Hessian on the corresponding segments allows one to obtain $\eta$ through the distance to the point of linearization. No such number follows from $C^1$-regularity alone.

If the physical transitions after a local removal have Lipschitz constants $L_j$ on the compared pairs, the successive estimate of the early modified table $Y_l$ and of the late removal $X_lT$ gives
\[
 \|Y_l-X_lT\|
 \leq\sum_{j=e}^{l-1}\delta_j\prod_{k>j}^{l-1}L_k.
\]
This follows from telescoping or from induction with local defects. For an actual reader $g=h\circ r$, where $r(x)=Ax+b$ is an affine complete stack, $\operatorname{Lip}h\leq K$, and $T_V$ is the second orthogonal removal projector, preserving constants, we compare the four-point mixed responses of the early and the late removal of the first direction. Two common terms cancel. For $E_b=Y_l-X_lT$ we have
\[
 \|C_{\mathrm{early}}-C_{\mathrm{late}}\|
 \leq K(\|AE_b\|+\|AE_bT_V\|)
 \leq2K\|AE_b\|.
\]
The affine map commutes with $T_V$ on tables, which gives the estimate. For a nonlinear $r$ one must instead take into account both explicit differences $r(Y_l)-r(X_lT)$ and $r(Y_lT_V)-r(X_lTT_V)$; commutation is not assumed. The observational law of Theorem~\ref{p03b:b5-5} allows one to use the constants of the actual suffix instead of products of physical constants.

\section{Proofs of the laws of extension and of interventions}\label{p03b:extension-proofs}

\paragraph{Extension of a single factor.}
The necessity of the conditions of Theorem~\ref{p03b:b6-1} follows from the chain of factorizations. For sufficiency we take $E_{\min}=E_{R^*}\vee\widetilde E_J$. Any chain between old points can be split into links of the old relation and stretches of $E_{R^*}$, including stretches passing through new points. The endpoints of each stretch of the second kind belong to $E_{R^*}|_{D\times D}$ and, consequently, to $E_J$. Therefore the new chains do not merge distinct old classes. Both generating relations are contained in $E_{P^*}$ if this signature is declared; consequently their closure is also contained in it. Minimality follows from the fact that any extension must contain both generating relations. Invertibility of the renaming of classes does not require the literal old labels to coincide; the requirement to extend only to the old labels is checked separately.

In each class of $P^*$ there are $a$ distinct old blocks and $b$ new classes of $R^*$ not meeting $D$. All the extensions are obtained by attaching some of the new classes to old blocks and partitioning the rest into new blocks. Their number in the given class equals
\[
 \sum_{k=0}^b\binom bk a^{b-k}\operatorname{Bell}(k),\qquad 0^0=1.
\]
The number obtained is the known generalized Bell number for partitions with distinct marked blocks \cite[formulas~(2)--(4), Section~1.1]{p03b-mezo2011}: the old blocks correspond to the marked elements, and the new classes to the remaining elements. This combinatorics is used here to count the extensions of a given quotient relation. For the entire system without operational constraints, the numbers multiply. Already one new class and two old blocks show why the coarsest extension need not be unique.

\paragraph{Closure of a multityped system.}
We start from $E_{\min}$ of each type, include the mandatory identifications and take the equivalence closure. We go through the pairs of compatible tuples that are componentwise equivalent in the current relations. Under strong descent, a mismatch of definedness means impossibility; if both results are defined, we add the pair of results to the relation of the output type. For weak descent only the defined pairs are compared. After each change we check the old relations, the target distinctions and the forbidden pairs. We repeat until stabilization. Each strict change decreases the total number of classes, so on finite domains the process terminates. Induction shows that every admissible solution contains the initial relations and each forced pair. Consequently a detected contradiction is irremovable, while the stabilized solution is minimal and does not depend on the order of the enumeration. Its admissible coarsenings exhaust the other solutions. On infinite domains this proof does not establish termination in finite time.

\paragraph{Interpolation and the remainder.}
For a finite set of distinct points there exists a linear functional distinguishing all of them: the forbidden functionals form a finite union of proper hyperplanes. One-dimensional Lagrange interpolation by the values of this functional gives a polynomial with an arbitrary table on the set. Therefore the restriction maps to $N$ and to $N\cup I$ are surjective onto the corresponding spaces of all tables. The kernel of the restriction from $N\cup I$ to $N$ has coordinates exactly in $I\setminus N$. A repeated appearance of one physical point does not create an additional coordinate; the response coefficients at this point are summed.

\subsection{Converse criterion for consistency of removal}\label{p03b:intervention-proofs}

For a fixed $a$ and two states $(a,z_1),(a,z_2)$, the removal along $f=(1,-1)$ replaces both $z$ by their mean. The commutation condition gives Jensen's equation for $z\mapsto g(a,z)$; continuity makes this map affine, $g(a,z)=J_a z+\gamma(a)$. Injectivity of $g$ implies injectivity of $J_a$.

On a list with supports $(a,a,b,b)$ take $f=(1,-1,1,-1)$ and the varied components $(v,0,0,0)$. This $f$ is orthogonal to all rows of the dictionary. The third component of the commutation equality has the form
\[
 \gamma(b)-\tfrac14J_bv
 =\gamma(b)-\tfrac14J_av.
\]
Hence $J_b=J_a=J$. For all $z_i=0$ the same condition shows that any finite dependence $\sum_i f_i h(a_i)=0$ implies $\sum_i f_i\gamma(a_i)=0$. Thus $\gamma$ is determined by a linear map on the linear span of the values of $h$, which can be extended to the entire finite-dimensional space of the dictionary. This gives $g(a,z)=Jz+Ch(a)$. Conversely, all such maps commute with the indicated removals: the supports are preserved, and $h(a)$ annihilates the removed direction.

The separate condition $g(a,z+v)=g(a,z)+Jv$ for all $v$ is equivalent to the form $g(a,z)=\gamma(a)+Jz$ with a single $J$; for bijective $g$ a bijection of the supports with the quotient of the output space by $\operatorname{im}J$ is induced. The regularity of this bijection requires a separate proof. If $g-\mathrm{id}$ is bounded on the full space, the linear part in $z$ must coincide with the original inclusion. For a fixed dictionary the class of compatible recodings need not be a group: for $h(a)=(1,a,a^2)$ the maps $(a,z)\mapsto(z,a)$ and $(a,z)\mapsto(a,z+a^2)$ belong to the class, while their composition $(a,z)\mapsto(z,a+z^2)$ does not. Closure under composition and inversion is ensured if the maps and their inverses preserve the corresponding spaces of the dictionary on all lists. For an infinite dictionary, a finite-dimensional representation $C$ does not follow from the argument given.

\subsection{Relative transport duality}\label{p03b:transport-proofs}

For any transport plan $\pi$ between the positive and the negative parts of a measure $\omega$ of zero mass,
\[
 \left|\int g\,d\omega\right|
 =\left|\sum_{x,y}\pi(x,y)(g(x)-g(y))\right|
 \leq L\sum_{x,y}d(x,y)\pi(x,y).
\]
We minimize over plans and apply the result to $\omega=\nu-\sigma$. The remainder of the natural values is bounded by $\sum|\sigma(n)|e_n$. If $\nu=0$, the response is zero without metric conditions.

The metric after the contraction of $N$ is the shortest-path distance with a permitted transition inside $N$ of zero cost. For two external points the optimal path either does not visit $N$ or passes through it; this gives the formula of Theorem~\ref{p03b:b6-4}. Functions that are zero on $N$ and Lipschitz with constant one correspond bijectively to the same functions of the quotient metric that are zero at $*$.

If the measure is zero, the required equality is trivial. For a nonzero measure on a finite set, the dual transportation problem has the constraints $a_i+b_j\leq d(i,j)$ on positive and negative atoms. For admissible dual variables the function $h(x)=\min_j(d(x,j)-b_j)$ is 1-Lipschitz; on positive atoms $h(i)\geq a_i$, on negative ones $h(j)\leq-b_j$. Its integral is not less than the dual objective. Together with the direct estimate and the strong duality of a finite linear program, this proves the equality of the transport norm and the supremum. Subtracting $h(*)$ does not change the integral of a measure of zero mass. For a constant $t$, the functions $t\pm Lh$ give the sharpness of the estimate of the difference of extensions. For an approximate natural table we apply to $f=g-g_0$ the soft-thresholding transformation $\operatorname{sgn}(f)(|f|-e)_+$: it preserves the Lipschitz estimate $L+L_0$, is zero on $N$ and differs from $f$ by at most $e$. This proves the last estimate. On a finite metric quotient, the cost of transporting a nonzero measure of zero mass is strictly positive, which gives the criterion for zero.

\paragraph{Boundary of geometric transfer.}
Let the natural points have the form $z_i=(u_i,v_i,u_iv_i)$ for the four combinations of signs, $\chi_i=u_iv_i$, and let $x_i=(u_i,v_i,0)$ be obtained by removing the third component. The barycentric coefficients of $x_i$ with respect to the natural tetrahedron $K$ form the $i$-th row of $1-\chi\chi^\top/4$, where $1$ denotes the identity matrix. One coefficient equals $-1/4$, so each $x_i$ lies outside $K$. The functions $H_0(z)=z_3$ and $H_1(z)=H_0(z)+\sum_i\chi_i b_i(z)$, where $b_i$ are smooth functions with small pairwise disjoint supports outside $K$ and $b_i(x_i)=1$, coincide on $K$, but have the contrasts $\tfrac14\sum_i\chi_i H_j(x_i)$ equal to zero and one, respectively.

Even an approximate equality of analytic functions on $K$ does not give a quantitative transfer without control outside $K$. Denote the barycentric coordinates by $\lambda_j$, the index of the negative coordinate of $x_i$ by $j(i)$, and $V(z)=\prod_j\|z-z_j\|^2$. The polynomials
\[
 h_{im}(z)=\frac{V(z)}{V(x_i)}
      \left(\frac{1-\lambda_{j(i)}(z)}{5/4}\right)^m
\]
equal one at $x_i$, vanish at the natural vertices and tend to zero uniformly on $K$ and at the remaining $x_k$. The matrix of their values at the modified points tends to the identity. Therefore bounded coefficients of a linear combination can specify the exact required values $\chi_i$ at $x_i$ while the combination tends to zero on $K$. It does not follow from this that the derivatives are uniformly bounded on an extended domain, or that such a sequence is realizable by a specific transformer.

\subsection{Tangent transfer}\label{p03b:tangent-proofs}

A twofold application of the fundamental theorem of calculus gives
\[
 C_l(t,s)=\int_0^t\int_0^s
 D^2g(X-uZ_U-vZ_V)[Z_U,Z_V]\,dv\,du .
\]
If $\rho$ is the modulus of continuity of the second derivative on the compared states, then the error after division by $ts$ on each probe is bounded by
\[
 \|Z_U\|\|Z_V\|\rho(t\|Z_U\|+s\|Z_V\|).
\]
On a finite table this gives convergence also in $L^2$. A nonzero projected limit ensures a nonzero response for all sufficiently small positive parameters.

For early removal $Y'(0)=-W$. We differentiate the mixed contrast first with respect to $s$:
\[
 \partial_s C_e(t,0)=Dg(X)[XP_V]-Dg(Y(t))[Y(t)P_V].
\]
Differentiation with respect to $t$ at zero gives
$D^2g(X)[W,Z_V]+Dg(X)[WP_V]$.
Continuity of the mixed derivative on a small admissible rectangle gives the limit of the ratio to $ts$ by the same integral argument. Since $Z_UP_V=0$, the difference of the limits equals $D^2g(X)[E,Z_V]+Dg(X)[EP_V]$. We apply the estimates of the derivatives and the contractivity of $Q$. Finally, adding and subtracting $DG_j(X_j)[X_jP_U]$ in the formula for $W_{j+1}$, we obtain the recursion for the defect. Its successive application gives the sum of the local defects with the subsequent products of norms. For an affine map the support term is annihilated by the projector, and for the identity branch two local terms cancel.

\subsection{Descent of a relation, refinement, and transfer of stochastic actions}\label{p03b:alg-proofs}

\paragraph{Proof of Theorem~\ref{p03b:alg-rel-desc}.}\label{p03b:alg-rel-proof}
Under condition~\eqref{p03b:alg-B2} we define $\bar F_a(\pi_i(z))$ as the unique element of $T_a(z)$ if it is nonempty, and leave the value undefined otherwise. Equality of the sets of results guarantees independence of the representative, and nonemptiness guarantees an actual lift. Conversely, if a partial operation preserves normal results and admits a lift from every representative of a defined class, then $T_a(z)$ equals one and the same singleton when defined and is empty when undefined. This gives necessity and uniqueness. For a composition, the condition of the next action holds for every attained intermediate representative; if the next operation is undefined, the set of its normal results is empty for all such representatives. Induction on the length of the composition gives the statement on actual chains. Failures of admissible calls and correct undefinedness are checked separately according to Definition~\ref{p03b:alg-relation}.

\paragraph{Proof of Proposition~\ref{p03b:alg-refinement}.}\label{p03b:alg-refine-proof}
Each refinement is the intersection of the previous equivalence with the kernels of the maps to sets of classes of successors, and therefore remains an equivalence. The number of classes does not decrease, and every strict refinement increases it by at least one. If a step does not change the relation, the following steps do not change it either, since the refinement rule is fixed. The number of strict steps is bounded by $N-N_0$. Let $E$ be any stable equivalence preserving the basic observations. It is contained in $E^0$. If $E\subseteq E^n$, equal sets of $E$-classes of successors have equal images in $E^n$-classes; hence $E\subseteq E^{n+1}$. Induction proves the maximality of the limit relation.

\paragraph{Proof of Theorem~\ref{p03b:alg-kernel}.}\label{p03b:alg-kernel-proof}
For an input measure $\nu$ and an output class $t$, under~\eqref{p03b:alg-C1}
\begin{align*}
 [(\pi_j)_*(\nu K_a)](t)
 &=\sum_z\nu(z)\sum_{y:\pi_j(y)=t}K_a(z,y)\\
 &=\sum_s[(\pi_i)_*\nu](s)\,k_a(s,t).
\end{align*}
Substituting a point measure in the reverse direction gives~\eqref{p03b:alg-C1}. The equality can be applied successively to each type-consistent kernel. For the approximate case, mixing of rows does not increase the mean TV error bounded by~\eqref{p03b:alg-C2}. If two input laws differ by $\delta$ in TV, then after applying the same stochastic kernel the distance is at most $\delta$: this follows from the nonnegativity of the entries of the kernel, from each row summing to one, and from the triangle inequality in $\ell^1$. Therefore at each step at most $\varepsilon_a$ is added. TV does not exceed one; for a nonzero initial error it is added to the sum. When the history is retained in the type, the same computation is carried out on its joint law. Instead of the maximum over rows one may take the mean bound with respect to the actual input measure.

\subsection{Two messages with one component}
\label{p03b:b7-example-proof}

\begin{proof}[Proof of Proposition~\ref{p03b:b7-example}]
For a token $t_i$ put $u_i=2t_i-1$. We take the embeddings $(u_i,0)$ and zero out the updates of both residual branches of the first block. Both vectors are preserved on the complete live boundary. We define the label
\[
 h=(u_1+u_2)/2.
\]
It is invariant under the permutation of the two values $u_i$, since it is determined by the number of ones. This property of the label does not require permutation symmetry of the transformer. The possible values of $h$ are $-1,0,1$.

The second block has one head. The queries and keys are zero, so at position~2 the weights of both permitted positions equal $1/2$. Before the attention we apply normalization with unit coefficients and an additive constant $\varepsilon>0$. At each input the denominator equals $\sqrt{1/2+\varepsilon}$. We take the value matrix and the output map of the head
\[
 \begin{aligned}
 W_V&=\operatorname{diag}\bigl(\sqrt{1/2+\varepsilon},0\bigr),\\
 W_O(v,w)&=(0,v).
 \end{aligned}
\]
The values equal $(u_i,0)$, so the head adds $(0,h)$ to $(u_2,0)$. With zero update of the fully connected part of the block, the state of the last position equals $(u_2,h)$.

After the final normalization with an additive constant $\varepsilon_f>0$, we choose an output matrix independent of the embeddings so that the logits are
\[
 \begin{aligned}
 \ell_0&=0,\\
 \ell_1&=\sqrt{1+\varepsilon_f}\,\log(3)\,
 \frac{h}{\sqrt{(1+h^2)/2+\varepsilon_f}}.
 \end{aligned}
\]
For $h=\pm1$ the roots cancel, and for $h=0$ the second logit is zero. Denote the probability of token~1 by $r$. Applying softmax we obtain
\[
\begin{array}{c|ccc}
\text{prefix} & 00 & 01,\ 10 & 11\\
\hline
h & -1 & 0 & 1\\
r & 1/4 & 1/2 & 3/4
\end{array}
\]

The distance between two such distributions equals the modulus of the difference of the probabilities of token~1. Up to $\eta=1/8$ all labels are distinguishable by Proposition~\ref{p03b:b7-precision}. At $\eta=1/8$ the observed probability $3/8$ is compatible with the left and middle labels, and $5/8$ with the middle and right ones. These two coincidences link all three labels into one component.

As long as $\eta<1/4$, the extreme labels are distinguishable. For the prefix $00$ the observed probability is strictly less than $1/2$, and for $11$ it is strictly greater than $1/2$. This gives a code of two messages. For $\eta\ge1/8$ a code of three would contain an adjacent pair. Finally, for $\eta\ge1/4$ the answer with probability $1/2$ is admissible for all three labels.
\end{proof}

\subsection{Proof of the completeness of the operational system of invariants}
\label{p03b:b-full-proof}

\begin{proof}[Proof of Theorem~\ref{p03b:b-full}]
We construct the system successively, checking the necessity of each link.

On each type the observation factor is uniquely determined by the equality relation of values. According to Theorem~\ref{p03b:b1-1}, the intersection of complete algebras corresponds to the union of relations with equivalence closure. A joint observation, on the contrary, corresponds to the intersection of relations. Therefore the common factor of joint classifiers and observations has exactly the form of item 1. Monotonicity of the union of relations with respect to inclusion and the decrease of the intersection when components are added give the surjections of item 2; their compositional consistency follows from uniqueness. Theorem~\ref{p03b:b1-2} exhausts the finite selection. The operator contracts determine the specific collision relations and compute the selection for each declared family; for a complete affine action this is, in particular, the saturation of the invisible directions, and for an arbitrary operator without additional hypotheses it is the exact relation of its actual collisions. In this way completeness is proved, and not only the sufficiency of specific constructions.

On the attained quotient types and the declared compatible tuples, Theorem~\ref{p03b:b3-1} gives a necessary and sufficient condition for each induced arrow. When it holds, every equivalent system of factors has unique bijections of types consistent with these arrows; the compositions are preserved by Theorem~\ref{p03b:b3-2}. The chain of complete live boundaries for a fixed original classifier is a special case of the factor order of item 1. The contextual, equivariant and relative specializations give the remaining statements of item 2 under their contracts. If $I=uv$ on four independent pairs of signs, then the common factors of $I$ with $u$ and with $v$ separately are constant, while the joint factor is nonconstant. The absence of an arrow from two constant factors does not refute completeness: it is detected by the exact necessary condition of descent.

For formation we separately include in the system the declared class of representable functions and its denominator. By Theorem~\ref{p03b:b4-1}, the formation module is the cokernel of the inclusion $U_v\hookrightarrow U_v+V_v$. The filtration and the intersections of coordinate supports from Theorems~\ref{p03b:b4-2}--\ref{p03b:b4-3} exhaust its relative classes. Under a compatible transfer of denominators this construction is consistent with the information factors and arrows already constructed. Without such consistency, the transfer of the complete information factor does not give a transfer of the bounded class. The laws of formation and of order are obtained for the same actual operations, and not from an assumption on the semantic structure of the subsequent chapters. Therefore the appearance of a relative class is compatible with the monotonicity of the complete algebra.

Accessibility and sufficiency of an arbitrary carrier are two factorizations in the lattice already constructed. Theorem~\ref{p03b:b2-2} gives their necessary and sufficient conditions; the requirement of invariance replaces the lower bound by the common factor, and the requirement of joint consistency first unites the observations. For relative classes the same selection is applied to an explicitly given intersection of requirements on a representative; the general criterion is given after Theorem~\ref{p03b:b2-2}. Thus item 4 does not introduce a separate heuristic selection criterion.

Upon extension of the domain we apply the same lattice, retaining the old relations as explicit constraints. For two natural points $(0,0),(1,1)$ the classifiers of the first and the second coordinate have a common distinguishing factor. Adding the point $(0,1)$ connects their classes through new links: the common factor becomes constant, although the restrictions of both original relations have not changed. Therefore, for an invariant extension one must check the restriction of precisely the joined relation, and not two independent restrictions. If the criterion holds, Theorem~\ref{p03b:b6-1} gives the minimal admissible relation and an exhaustive parametrization of the others. The closure for actual operations adds only the forced pairs, and every admissible solution must contain them. Thus either a compatible system has been constructed, or the absence of such a system under the given requirements has been proved. The exact sequence of the natural remainder and the criterion of consistent removal separate the definable responses from additional actions that do not follow from the natural table.

Finally, metrics and derivatives are introduced on the constructed factors and actual observations only under the corresponding conditions. Theorems~\ref{p03b:b5-1}--\ref{p03b:b5-5} and \ref{p03b:b6-4}--\ref{p03b:b6-5} give all the stated quantitative conclusions, including the conditions for a nonzero mixed response and the necessary defect terms. They are not used for an unjustified strengthening of the qualitative part and do not form an exhaustive classification of all possible numerical metrics. All the constructed objects are defined by relations, functions and declared transitions; their uniqueness is understood up to a consistent isomorphism. This completes the construction and the proof of completeness.
\end{proof}

\section{Proofs for the chapter on the trained transformer}\label{c4:appendix}
\subsection{Proof of the theorem on the recognition hierarchy}
\label{app:p04:ladder-L}
We prove Theorem~\ref{p04:ladder-L}.
For a natural complete continuation $w$, from the chain rule and Definition~\ref{p04:o6} we have
\[
 \ln\frac{P_x(w)}{Q_\theta^x(w)}
 =\sum_{t=1}^{|w|}\ln
 \frac{p_{xw_{<t}}(w_t)}{q_\theta(xw_{<t})(w_t)}.
\]
Averaging over $P_x(w)=P(xw)/P(x)$ and regrouping over all $x'\succeq x$ and the next symbol, we obtain the weight $P(x'a)/P(x)$ for the corresponding logarithm. Therefore
\[
 \operatorname{KL}(P_x\Vert Q_\theta^x)
 =\frac1{P(x)}
 \sum_{\substack{x'\in\Xi\\x\preceq x'}}P(x')
 \operatorname{KL}(p_{x'}\Vert q_\theta(x'))
 =\frac{\Delta_x(\theta)}{P(x)}.
\]
This is a specialization of the chain rule for KL \cite[Sec.~2.4, Eq.~(4)]{ltint-training-hutter2003}. The finite tree is normalized, branches of zero natural mass make no contribution, and the predictions on the natural support are positive. Pinsker's inequality
$\operatorname{KL}(p\Vert q)\ge2\operatorname{TV}(p,q)^2$
gives~\eqref{p04:ladder-tv}; the coefficient corresponds to the convention $\operatorname{TV}=\tfrac12\|p-q\|_1$ \cite{ltint-training-fedotov2003}. The formal verification also used the well-known scalar estimate given by Garling \cite[Theorem~3.6.1]{ltint-training-garling2007}.

Both distributions of variants are obtained by one kernel $\kappa_k$, and
\begin{align*}
 &\sum_\tau\left|
 \sum_w(P_x(w)-Q_\theta^x(w))\kappa_k(\tau\mid xw)\right|\\
 &\qquad\le\sum_w|P_x(w)-Q_\theta^x(w)|
 \sum_\tau\kappa_k(\tau\mid xw)\\
 &\qquad=\sum_w|P_x(w)-Q_\theta^x(w)|.
\end{align*}
Division by two gives~\eqref{p04:ladder-sem}. The difference of the probabilities of a single class does not exceed the total variation; hence the estimate of the reliability of recognition. Squaring the inequality gives the price of the error $\Delta_x\ge2P(x)\tau_0^2$. The nesting of the cylinders gives the monotonicity of the masses, and the nesting of the sets of summed prefixes together with the nonnegativity of KL gives the monotonicity of $\Delta_x$. The refinement of the model distribution is established in Lemma~\ref{p04:o6-refine}.

\subsection{Computation through the continuation operators}\label{c4:app-a}

The initial derivatives of the complete composition, the integral transfer, and the differential of attention are given by Theorems~\ref{ltint:p00:f08}, \ref{ltint:p00:f09} and~\ref{ltint:p00:f10}. In this appendix we derive the special norms and remainders needed for the estimates for the trained transformer.

\subsubsection{Estimates of the first and second derivatives}
Consider a finite computation graph in a given context.
In each vertex we specify a domain containing all attainable
values under the indicated variations of the inputs. Let $\ell_{va}$ and
$m_{vab}$ bound the norms of the first and mixed second derivatives
of the local function $F_v$ with respect to the input places $a,b$. For an input $k$
put $L_{ki}=\mathbf1_{\{k=i\}}$, $M_{kij}=0$, and for data independent
of the ports put all these numbers equal to zero. We then compute
in the order of the graph
\[
 L_{vi}=\sum_a\ell_{va}L_{ai},\qquad
 M_{vij}=\sum_a\ell_{va}M_{aij}+
                \sum_{a,b}m_{vab}L_{ai}L_{bj}.
\]
Here
\begin{itemize}
\item $L_{vi}$ bounds the norm of the derivative at the vertex $v$
with respect to the original port $i$,
\item $M_{vij}$ bounds the norm of the second derivative at this vertex
with respect to the ports $i$ and $j$.
\end{itemize}
Both estimates follow by induction from the rule of differentiation
of a composition and the triangle inequality. The second sum also accounts for the meetings
of two paths at one vertex. Repeated accesses to a single record
are counted over all places of use. At the output we obtain
the bounds for~\eqref{c4:remainder}.

\paragraph{Attention.}
For a single row of a head with a fixed nonempty mask
$A=\sum_j p_j v_j$, where $p=\operatorname{softmax}s$,
$s_j=\langle q,k_j\rangle/\sqrt{d_k}$. We take the maximum of the norms
over positions. Let $Q_0,K_0,V_0$ bound the norms of the queries, keys,
and values, and let $q_w,k_w,v_w$ be the norms of the linear parts of the corresponding
maps, taking into account positional transformations. Then
\[
 \ell_s=(Q_0 k_w+K_0 q_w)/\sqrt{d_k},\qquad
 m_s=2q_w k_w/\sqrt{d_k}.
\]
Indeed, upon the second differentiation of the inner product
two mixed summands remain. For the probabilities
\begin{align*}
 Dp[h]_j&=p_j(h_j-\mathbb E_p h),\\
 D^2p[h,k]_j&=p_j\big((h_j-\mathbb E_p h)(k_j-\mathbb E_p k)
                         -\operatorname{Cov}_p(h,k)\big).
\end{align*}
In the norm of the sum of moduli the first row is bounded by $\|h\|_\infty$,
the second by $2\|h\|_\infty\|k\|_\infty$ by the Cauchy--Schwarz inequality
and the bound of the variance by the second moment. Differentiating $A$, we obtain
\[
 \ell_A=v_w+V_0\ell_s,\qquad
 m_A=V_0(m_s+2\ell_s^2)+2v_w\ell_s .
\]
When the heads are combined into a Euclidean direct sum we take the root
of the sum of squares of the bounds and account for the output matrix.
If the keys and values are already in memory, their reading enters
the graph as separate inputs.

\paragraph{Local transformations.}
Let $t_i$ bound the modulus of the activation function and of its derivatives
of order $i=0,1,2$ on the attained arguments. For
$W_2\sigma(W_1x)$ it suffices to take
$\ell=\|W_2\|t_1\|W_1\|$, $m=\|W_2\|t_2\|W_1\|^2$.
For $W_o(\sigma(W_gx)\odot W_ux)$ with $\|W_ux\|_\infty\le U_0$
the product rule gives
\begin{align*}
 \ell&=\|W_o\|(U_0t_1\|W_g\|+t_0\|W_u\|),\\
 m&=\|W_o\|(U_0t_2\|W_g\|^2+2t_1\|W_g\|\|W_u\|).
\end{align*}
For $N(x)=\Gamma x/s$, $s^2=\varepsilon+\|x\|^2/d$, $s\ge s_0>0$,
the first derivative before multiplication by $\Gamma$ equals
$(I-xx^*/(ds^2))/s$. Its norm is at most $1/s$.
Upon the second differentiation three terms have norm at most
$\|x\|/(ds^3)$ each, and the last one $3\|x\|^3/(d^2s^5)$.
From $\|x\|\le\sqrt d\,s$ we obtain $m=6\|\Gamma\|/(\sqrt d\,s_0^2)$.
The preliminary subtraction of the mean is an orthogonal projection.

\paragraph{Sequence of residual blocks.}
For $x\mapsto x+U_l(x)$ with bounds $u_l,v_l$ of the derivatives of $U_l$
and a linear output of norm $w$ the recursion gives
\[
 M\le w\sum_l v_l\prod_{k<l}(1+u_k)^2\prod_{k>l}(1+u_k)
 \le w\exp(2\textstyle\sum_l u_l)\sum_l v_l .
\]
The first derivative enters twice before the place of the second variation.
In a homogeneous cut with one port it suffices to take
$B_0=MS^2/(2\sqrt{\mu_0})$. The writing of the new memory and the final
normalization require their own operators.

\subsubsection{Directional derivatives and numerical error}
For two given input directions denote the first variations
by $A,B$ and the mixed one by $C$. At each node, for tuples
of input variations, we obtain
\[
 A_v=DF_v[A],\quad B_v=DF_v[B],\quad
 C_v=DF_v[C]+D^2F_v[A,B].
\]
At the input $C=0$. For $A=B=R_U$ this gives the quantity $K$ from
Theorem~\ref{c4:t172} before centering. The signs of the summands are preserved.

In the binary case let $k(t,h)=D^2g(W_0+tp+hr)[p,r]$.
Then $|\beta|\le(\mathbb E|k|^2)^{1/2}\le\sup|k|$ on the uniform
square $[-1,1]^2$. With proved Lipschitz constants $L_t,L_h$
in each coordinate and values $k_{ij}$ at the centers of equal
cells of an $N\times N$ grid
\[
 \left|\beta-N^{-2}\sum_{i,j}k_{ij}\right|
 \le(L_t+L_h)/(2N).
\]
Indeed, the mean absolute deviation of each coordinate
from the center of a cell equals $1/(2N)$. Bounds on the third derivatives
along $p,r$ give such constants. To prove $j>0$
it suffices to verify
\[
 \frac1{N^2}\sum_{i,j} k_{ij}
 +\frac{L_t+L_h}{2N}+\varepsilon_{\rm num}<\alpha_0 ,
\]
where $\varepsilon_{\rm num}$ bounds the error of computing the mean,
and $\alpha_0\le\alpha$ is established from the natural predictions.
The values $k_{ij}$ are summed with their signs.
Without control between the grid nodes the conclusion does not follow.

\subsubsection{Transfer to the write site}\label{c4:transfer}
Let $W(x)$ be given at an earlier complete live boundary (Definition~\ref{ltint:p00:boundary}), and let before the appearance of the
context the transition $Z=F(W)$ act without new variable inputs.
Suppose that a single affine part $Az+b$ approximates $F(z)$
with remainder $r(z)$ on both tables. Put $P=P_U$,
$\|r(W)\|\le\varepsilon_n$, $\|r((I-P)W)\|\le\varepsilon_d$.
Then
\[
 F((I-P)W)-(I-P)F(W)=r((I-P)W)-(I-P)r(W),
\]
since $P$ preserves linear relations and annihilates constants.
The norm of the difference is at most $\varepsilon_d+\varepsilon_n$.
Therefore, for a Lipschitz constant $L_G$ on both inputs of the reader (Definition~\ref{c4:r-port})
and for a positive margin of Theorem~\ref{c4:t171},
\[
 j_U^{\rm early}\ge a_{*U}-e-B_U-L_G(\varepsilon_d+\varepsilon_n).
\]
Here the contraction under projection and the unit norm of the direction
of the natural response are used. The same correction applies to the strengthened sign.
If there are additional writes depending on $x$ on the path,
they must be included in the early boundary or estimated separately.

\subsection{Finite realizations and joint training}\label{c4:b-1-b-3-b-12-b-13}

The general finite realization apparatus is given by Theorems~\ref{ltint:p00:f16} and~\ref{ltint:p00:src:a11:thm:bridge}; here a concrete program, the preservation of differences under interventions, and the attainment of the conditions in the course of training are additionally required.

\subsubsection{Two auxiliary facts}

\begin{lemma}[Minimum-norm solution]\label{c4:min-norm}
Let $A$ be surjective, let $\ell$ be the sum of logarithmic losses
over positive target rows with positive weights in the space
of centered logits, and let $T$ be its minimizer in the argument.
From zero the gradient flow for $\ell(Au)$ and gradient descent
with a sufficiently small constant step converge to $A^*(AA^*)^{-1}T$.
\end{lemma}
\begin{proof}
All increments lie in $\operatorname{im}A^*$. On this space
$A$ is bijective. The sublevel sets of $\ell$ are compact, since for a row $y$
its loss is at least $\max y_i-\sum p_i y_i$, and the latter quantity
is at least $(\min p_i)(\max y_i-\min y_i)$. On a sublevel set the Hessian
is positive definite with a common lower bound in centered
coordinates. From above it is bounded globally by the variance formula.
We obtain strong convexity on the sublevel set and a decrease of the loss
for a sufficiently small step. As in the proof of
Theorem~\ref{c4:t37}, the excess tends to zero geometrically
(exponentially for the flow). In the subspace there is a unique
preimage of $T$ orthogonal to the kernel of $A$. It has the minimal norm.
\end{proof}

\begin{lemma}[Different visit frequencies]\label{c4:slow}
Let $f$ have a minimum at $x_*$ and Hessian $\ge hI$, $h>0$,
in a closed ball with center $x_*$, and let $g$ be smooth. For the joint
gradient flow $f(x)+\epsilon g(x,u)$ from the interior of the ball
we introduce the time $s=\epsilon t$. Let $v'=-\nabla_u g(x_*,v)$,
$v(0)=u(0)$, and let this solution exist up to $S$. Then for sufficiently
small $\epsilon>0$ on $[0,S]$
\begin{align*}
 \|x(s)-x_*\|&\le D\exp(-hs/\epsilon)+
     C\epsilon(1-\exp(-hs/\epsilon))/h,\\
 \sup_{0\le s\le S}\|u(s)-v(s)\|&\le K_S\epsilon,
 \qquad D=\|x(0)-x_*\|.
\end{align*}
\end{lemma}
\begin{proof}
In a closed tube of radius one around the trajectory $v$ and in the indicated
ball we bound $\|\nabla_x g\|$ by a number $C$. Before the first exit
the upper right derivative of the distance to $x_*$ is at most
$-h\|x-x_*\|/\epsilon+C$. Integration gives the first estimate,
and its integral does not exceed $\epsilon(D+CS)/h$.
By the Lipschitz property of $\nabla_u g$ on the enclosing compact set with constant
$M$ and Gr\"onwall's inequality one can take
$K_S=M\exp(MS)(D+CS)/h$. For small $\epsilon$ both estimates exclude
the first exit.
\end{proof}

\subsubsection{How to realize a finite program}
We describe the passage from operations on tables to a single finite
transformer profile. All lengths are bounded, the masks are causal,
and each permitted attention row contains at least one place.
The initial symbol is distinguished, and the positions in the construction are determined
without reference to future words. The number of working coordinates and the width
of the local blocks are chosen before training.

\paragraph{Averages and selectors.}
With zero query and key matrices attention with the usual softmax
is uniform. The values select the necessary memory regions, and the result
is written into free coordinates of the residual vector. A constant
coordinate allows one to specify biases by linear maps.
At different finite nodes we choose a linear form with distinct
values $t_i$, excluding a finite union of hyperplanes.
The functions
\[
 p_i(t)=\prod_{j\ne i}(t-t_j)/(t_i-t_j)
\]
give selectors of the necessary rows. To realize a single table in a single
local block, linear combinations of the functions
$\operatorname{SiLU}(K(t-b_i))/K$ also suffice. We choose $b_i$ strictly between
neighboring values in increasing order, $b_1<t_1$.
As $K\to\infty$ the matrix of values tends to a lower triangular one
with positive diagonal, hence it is invertible already at finite $K$.
This allows one to realize a table without adding blocks.
In a block with coordinatewise multiplication we take the second factor
equal to one. There exact bilinear operations before normalization
are obtained from two branches by the identity
$\operatorname{SiLU}(t)-\operatorname{SiLU}(-t)=t$.
For a family with variable coefficients we choose fixed
selectors by the prefix code, and place the coefficients in the output
matrices. The product of a selector and a passed value is realized
by the second branch of the multiplication. For general polynomials a finite
number of such blocks is allowed.

\paragraph{Normalization and modification of messages.}
We encode the working vector $z$, including the constant coordinate,
as $\rho z$, $\rho>0$. With normalization scale $\sqrt\varepsilon$
in decoded units we obtain
\[
 N_\rho(z)=z(1+\rho^2\|z\|^2/(d\varepsilon))^{-1/2}.
\]
The input matrices compensate $\rho$, and the output ones return this
factor into the new record. On a fixed compact set $N_\rho$
tends to the identity together with the first two derivatives,
since the expression is smooth at $\rho=0$. For a finite composition
this convergence is preserved by the chain rule, including with respect to
parameters entering affinely into the chosen matrices. We take a compact set
with a margin around all reference trajectories. At the next node
the uniform convergence of the predecessors keeps the input in this
compact set for sufficiently small $\rho$. Since the number of nodes is finite,
a single $\rho$ suffices.

On the complete live boundary the projection removal is a fixed
bounded linear operation on a finite table of actual
messages. Therefore the induction continues after the removal as well,
if the changed trajectories are included in the compact set. In particular, one must include all keys and values that
can still be read, and the computation of the attention weights themselves. For zero
keys their removal changes nothing. In the construction of
Theorem~\ref{c4:t22} the matrix of the sixth block at all nodes,
including the changed ones, after the last normalization in decoded
units has the form $I+o(1)$. This justifies the inversion of the
finite matrix in the proof.

\paragraph{Early removal.}
In the reference program the fourth block first writes at the distinguished position
$h=\sum_i a_i p_i(b)$, zero for zero coefficients.
The fifth block transfers this value linearly into the mean, and the known
length is compensated upon reading. Before the write the messages crossing the boundary
depend on the separate roles, and after it on the way to the reading
there are no new joint messages from the lower positions. The removal at the moment of
the write and in the passed values gives one and the same row:
the linear transfer commutes with the projection. In a finite smooth
profile both changed tables converge to this row, whence
$\beta_e-\beta\to0$. In the presence of additional paths the estimate
of Subsection~\ref{c4:transfer} is required.

\paragraph{From the flow to the update of all parameters.}
On a fixed finite interval of a smooth reference flow
the explicit Euler method converges uniformly. Indeed, in a compact
neighborhood of the trajectory the error satisfies
$e_{n+1}\le(1+hL)e_n+Ch^2$ for step $h$, whence $e_n=O(h)$
for bounded $nh$ and there is no exit from the neighborhood for small steps.
We choose a finite number of steps. The convergence of the first derivatives
of the loss gives the convergence of all these steps by induction.

Let the chosen free coefficients $a$ be written into the actual
parameters as $\Theta=\Theta_0+A a$. A step from zero in $a$ corresponds
to a step in $\Theta$ with the factor $AA^*$ at the gradient. In a fixed finite profile we replace it by
\[
 P=AA^*+\delta I,\qquad\delta>0 .
\]
All independent directions are now available. The finite composition
of steps $\Theta\mapsto\Theta-hP\nabla L(\Theta)$ is continuous in
$P$ and the initial state. Any finite set of strict margins
is preserved for sufficiently small $\delta$, and then in open
neighborhoods of the parameters and of the positive definite matrix $P$.
This is Euclidean descent in the coordinates $P^{-1/2}\Theta$.
The argument refers to a finite horizon. It does not automatically carry over
the limit minimum under a perturbation of the metric.

\subsubsection{Proof of finite attainability}\label{c4:finite}
We prove the second part of Theorem~\ref{c4:t170}. At the lower step
$h=a uv$ is computed from the two roles. At the upper step the stored
$h$ and, separately, $u,v$ are available. In normalized units
\[
 Y_1=a\chi,\qquad Y_2=w(bh+\kappa c uv)=z\tau,\qquad z=ab+\kappa c .
\]
Here $c$ is a trainable scalar. The scale $\kappa>0$ is chosen before
training. On the two binary outputs the natural loss has the form
$f(a)+g(z)$ with $f=p_1\ell$, $g=p_2\ell$ for positive total
visit weights. Indeed, upon a change of sign two
probabilities and two predictions are permuted. The remaining rows give a constant background.

We start from zero. First put $\kappa=0$. Then
\[
 \dot a=-f'(a)-b g'(ab),\qquad \dot b=-a g'(ab).
\]
On the faces of the nonnegative quadrant the field points inward
or tangentially. The decrease of the loss bounds $a$ and $ab$,
since both functions grow at infinity. For $a\ge1$ this
also bounds $b$. On the intervals $a\le1$ we have
$(a^2-b^2)'=-2af'(a)\ge0$.
If an interval begins at zero, then $b^2\le a^2$. If it begins
at $a=1$, then $b$ does not exceed its initial value on it.
We obtain a compact trajectory. The integral of the square of the gradient is finite,
and the gradient is uniformly continuous in time, hence it tends
to zero. At $a=0$ the first component of the field is strictly positive.
For $a>0$ stationarity requires $ab=1$, and then $a=1$.
Consequently $(a,b)\to(1,1)$.

We choose a finite moment when $|a-1|,|ab-1|<0.01$.
By the continuous dependence of the solution on $\kappa$ on this interval,
for sufficiently small $\kappa>0$, already with the update
$\dot c=-\kappa g'(z)$, we have
\[
 |a-1|,|z-1|<0.02,\qquad |\kappa c|<0.04 .
\]
On the rectangle $|u|,|v|\le1$, $|h|\le|a|$, for fixed
parameters we differentiate $bh+\kappa c uv$ with respect to three independent
inputs. One cannot substitute $h=auv$ before taking derivatives, since
the removal changes $h$ while preserving $u,v$. We obtain
\begin{align*}
 L_u,L_v&\le|\kappa c|, & L_h&=|b|,\\
 R_u=R_v&=1, & R_h&=|a|.
\end{align*}
By Theorem~\ref{c4:t75}
\[
 C_{\rm cut}\le |ab|+2|\kappa c|\le |z|+3|\kappa c|<1.14.
\]
Since $\ell''\le(\log3)^2/4$ and $\ell'(1)=0$, we have
$\Delta_i\le(\log3)^2(0.02)^2/8<0.000061$.

For the passage to an actual network we single out different coordinates
of the attention values for the two role positions and for the write of $h$.
At the other positions the corresponding value is zero. With constant
attention weights the length is compensated by a linear factor.
At the lower position we compute the product of the roles and write $h$,
at the upper one we multiply the passed value and the product from the bypass branch
by $w$ and apply the output coefficients. The choice of position and phase
depends only on fixed markings and on the context. On the entire
mixed domain $u,v,h$ vary independently, hence in the reference
the other variable ports have zero derivative of influence.
For the complete vocabulary we take the logits outside the pair equal to
a sufficiently large negative number. Their contribution to the loss
and its derivatives is uniformly small on the compact set.

We enlarge the rectangle with a small margin. The convergence proved above
of the first derivatives with respect to all input ports gives the convergence of the upper
bounds of sensitivity, since the difference of suprema is bounded by
the supremum of the difference. With constant reference keys their deviations
tend to zero for bounded derivatives. This also accounts for those
coordinates that did not affect the reference response. The scale of each
port and the inverse scale of the derivative cancel in $L_i R_i$.
We use the finite passage to gradient steps, then to
a smooth profile and a positive definite step matrix.
The strict margins allow us to preserve simultaneously
$\Delta_i<0.0010$ and $C_{\rm cut}<1.20$.

\subsubsection{Acquisition of the code under competition of paths}\label{c4:competition}

\paragraph{Proof of Theorem~\ref{c4:t121}.}
The fourth block, from the indicators of the original rows, writes free
vectors $a_x$ upon the arrival of $x$. They also define the lower logits.
The fifth block passes them on, and the sixth, by the context, selects the common
matrix $A_c$. From the code of the complete prefix the sixth block independently
selects the row $d_{x,c}$. For this the products suffice
of the indicators and of the passed coordinates described above.
The direct path receives the code from the separate original messages.
By the conditions on $\xi$ they do not change under the removal. The lower write
occurs exactly once. Consequently, as in the proof of
Theorem~\ref{c4:t120}, after the removal only the direct path
remains in the chosen contrast.

The sum of the natural losses has the form $f(a)+\epsilon g(a,u)$
up to a common factor and a constant background, where
$u=((A_c),(d_{x,c}))$. The minimum of $f$ is attained at $a=h^*$,
and on each fixed ball the Hessian of the lower loss is bounded
below by a positive constant in centered coordinates.
From zero at $a=h^*$ the reduced flow converges by
Lemma~\ref{c4:min-norm}. We choose a finite slow time $S>0$
at which the strict margin of the condition of the theorem is preserved and
the required accuracy is obtained with a margin. By Lemma~\ref{c4:slow}, for small
positive $\epsilon$ both results are preserved in the joint
flow from zero. On a finite family one can simultaneously preserve
all strict comparisons separating the classes. If the $\xi$-coefficient
of the code were zero, the early removal would change nothing, contrary to
the strengthened sign. The finite transfer to all parameters and the continuity of
the early removal complete the proof.

\paragraph{Proof of Theorem~\ref{c4:t119}.}
In the binary problem one can use the true loss in the presence of
zero target probabilities. For the two responses we set the model
probabilities $p_+=3/4-\delta/2$, $p_-=1/4-\delta/2$ and distribute
$\delta$ equally among the remaining tokens, $0<\delta<1/2$.
For the opposite sign we interchange the first two probabilities.
Let $m,d$ be the half-sum and half-difference of the logarithms of these vectors.
For the positive sign the loss of the model with logits $m+dt$ on the
original distribution has at $t=1$ the derivative
$\tfrac12\log(p_+/p_-)(p_+-p_--1/2)=0$ and a positive second
derivative $\operatorname{Var}_{q_t}d$. For the negative sign
it suffices to replace $t$ by $-t$. The normalized contrast at $t=1$
equals $c_\delta=\log(p_+/p_-)/\log3\to1$.

For the four first rows $i$ we train from zero the numbers $\theta_i$.
For each of the two contexts $w$ there is one common coefficient
$\eta_w$ and four independent coefficients of the direct path $z_{iw}$.
They also start from zero. The upper argument has the form
\[
 \eta_w\theta_i+\kappa z_{iw}.
\]
The signs $\chi_i,w$ are used only in the analysis. In the orthogonal
coordinates $x_i=\chi_i\theta_i$, $y_w=w\eta_w$,
$r_{iw}=\chi_i w z_{iw}$ the lower loss has its minimum at $x_i=1$,
and the upper one at $x_i y_w+\kappa r_{iw}=1$.
For fixed $x_i=1$ the minimum-norm solution on each
$w$ minimizes $y_w^2+4(1-y_w)^2/\kappa^2$.
For $\kappa=1$ we have $y_w=4/5$ and $r_{iw}=1/5$.
Thus $\alpha_1=\alpha=c_\delta$,
$\beta_e=\beta=c_\delta/5$ in the reduced limit.

To separate the frequencies we provide, after ``along'', two equivalent
names of the relation. The main form is chosen with probability
$\epsilon$, its variant with probability $1-\epsilon$.
Both forms are admissible and distinguishable as prefixes. On the variants we assign
a reading constant in the trainable coefficients by separate selectors.
Therefore the weight of the first group remains $1/4$ per row, and the weights of the eight
main continuations equal
$\epsilon\,P(\text{``along''}\mid\chi_i)/8$. This change of the distribution
of visits is used only in the given example.
We choose first a small $\delta$, then a finite $S$ and a small
$\epsilon$ by Lemma~\ref{c4:slow}. All the strict margins of the
theorem arise, including the probability above $1/2$. We transfer them to the finite
steps of the smooth profile. For a zero initial write matrix
$\mathbb E[\chi h]=0$, and at the end the modulus of this coefficient
$d_h$ is positive. Narrowing the open neighborhoods of the step and of the start,
we obtain both stated estimates through $d_h$.

\paragraph{Why the lower signal launches the upper parameters.}
We also examine two limiting situations in the reference problem.
With the bypass switched off, after the indicated change of signs the arguments
of the losses have the form $x_i$ and $x_i y_w$. More generally, let
$M_j(x)=\prod_i x_i^{a_{ji}}$ with nonnegative integer exponents,
and let the loss equal $\sum_j \mu_j\phi_j(M_j)$ with $\mu_j>0$.
Let the smooth $\phi_j$ have a derivative of the sign of $t-1$ for $t\ge0$
and a minimum at one. In the flow from zero the nonnegative orthant
is invariant. On the face $x_i=0$ the summand of the field is either zero
or has the factor $-\phi'_j(0)>0$ and a nonnegative product.
The function
\[
 V=\sum_i v(x_i),\quad v(t)=\tfrac12 t^2\log t-t^2/4+1/4,\quad
 v(0)=1/4
\]
is nonnegative, tends to infinity as one goes to infinity, and
satisfies
\[
 \dot V=-\sum_j\mu_j\phi_j'(M_j)M_j\log M_j\le0 .
\]
Indeed, $v'(t)=t\log t$, and the sum of the contributions to the derivative
of a single monomial equals $M_j\log M_j$ with continuous extension at zero.

We add the index $i$ if in some row $a_{ji}=1$ and all
other indices with positive exponent in it have already been added.
When all indices have been added in this way, for each $t>0$ all coordinates
are positive by induction and the strict direction of the field on the
corresponding face. After any $t_0>0$ they are separated from zero:
on the resulting compact set, for sufficiently small $x_i$ all monomials containing
it are less than one and $\dot x_i\ge0$. Then $-\dot V$
is integrable and uniformly continuous, hence it tends to zero.
At every limit point all monomials equal one. The chosen
rows of exponents give a triangular matrix with ones on the diagonal,
so that $A\log x=0$ implies $x_i=1$ for all $i$.
In our problem first the four $x_i$ are added, then the two $y_w$.
For positive $\phi_j''(1)$ the Hessian at the unit point equals
$A^*\operatorname{diag}(\mu_j\phi_j''(1))A>0$.
Therefore in a small ball strong convexity is preserved under small
$C^2$-perturbations. The minimum stays inside by the strict separation
of the boundary of the ball, and the entry into its neighborhood is preserved by continuity
on a finite time. This gives local convergence for a smooth
realization as well, when the indicated six parameters are varied.

\paragraph{Small nonzero bypass.}
For $\kappa>0$ an exact minimum also exists at $x_i=1$, $y_w=0$,
$r_{iw}=1/\kappa$. In it the upper prediction is obtained entirely through the bypass.
We show why the existence of this solution does not prevent reaching another one.
Near $(\mathbf1,\mathbf1,0)$ put
$D=(d,e,r)=(x-\mathbf1,y-\mathbf1,r)$,
$b_{iw}=x_i y_w+\kappa r_{iw}-1$. The derivative of the upper argument
along $D$ equals $b_{iw}+d_i e_w$.
On a small ball of radius $R$ with $0<\kappa\le1$ the second derivatives
of the scalar losses are bounded above and separated from zero below.
Therefore, with constants independent of $\kappa$,
\begin{align*}
 \langle\nabla L,D\rangle&\ge
 c(\|d\|^2+\|b\|^2)-CR\|d\|\|b\|,\\
 \|\nabla L\|^2&\le C'(\|d\|^2+\|b\|^2).
\end{align*}
The first estimate follows by summation over rows and the Cauchy--Schwarz
inequality for the mixed term, the second from the boundedness of the Jacobian.
After decreasing $R$ the distance to the center does not increase either under
the flow or under a sufficiently small gradient step, as is seen by
expanding the square of the distance. The entry into the ball follows
from the case $\kappa=0$ by continuity on a finite interval.
For fixed $\kappa>0$ the Jacobian of the map $(x,y,r)\mapsto(x,b)$
is surjective thanks to the independent $r_{iw}$. Applying on this ball
the length estimate from Theorem~\ref{c4:t37}, we obtain convergence to the exact
minimum of the reference. To the general smooth profile we transfer the required
strict inequalities at a finite step.

\paragraph{Limiting share for equal scales.}
For fixed $\kappa>0$ in slow time consider
$H_\epsilon=f/\epsilon+g$, subtracting the minima of the scalar losses.
Here $f$ sums the lower losses, and $g$ the upper ones before multiplication
by the relative frequency $\epsilon$.
In a small ball near the reduced limit the smallest singular
value of the adjoint Jacobian of the map $(x,b)$ is bounded below by $\sigma>0$.
Let $h,H$ bound below and above the second derivatives
of the scalar losses, and $m>0$ be the minimum of the original positive weights.
For $\epsilon\le1$ the square of each new weight is at least this
weight multiplied by $m$. Therefore
$\|\nabla H_\epsilon\|^2\ge2\sigma^2 h^2 m H_\epsilon/H$.
At the moment $S>0$ from Lemma~\ref{c4:slow} we have $f=O(\epsilon^2)$
for fixed $S$, while $g$ is made arbitrarily small by choosing
first $S$, then $\epsilon$. The estimate of the remaining path length
keeps the flow in the ball and gives the exact limit as close
to the reduced solution as required. In particular, for
$\kappa=1$ the limiting share of the bypass tends to $1/5$
as $\epsilon\downarrow0$.

\subsubsection{Negative sign in all directions}\label{c4:negative}
In the cyclic example with $k=4$ we write at the lower prefix
$h=e_{u+v}-\bar e$ and pass it on by averages. The projection onto the entire
space of centered functions of $u+v$ annihilates this write
and preserves the original messages of the separate roles. The natural
and the changed nodes are distinct thanks to the nonzero write and the code
of the complete prefix. As in Theorem~\ref{c4:t22}, we assign to them
respectively $T_*$ and $2T_*$. For each nonzero centered
$f(s)$ the vector $\mathbb E_s f(s)e_{s+c}$ is a permutation of the values
$f/4$ and has zero mean over $c$. Consequently $A_*$ is injective
and $M=-A_*^*A_*<0$. Moreover, the most probable alternative
is preserved for each input. The strict sign is stable under a sufficiently
small perturbation of both tables.

\subsection{Natural joint contrasts and their coverage}

\paragraph{Proof of Theorem~\ref{c4:alg-G3} and Proposition~\ref{c4:alg-G5a}.}\label{c4:alg-contrast-proof}
The first equality for $d_p$ follows from the doubled conditional variance~\eqref{c4:alg-C4}. For the error $e_x=q_x-p_x$ the same formula gives
\[
 \mathbb E\|e_x-e_{x'}\|^2
 =2\mathbb E\|e_x-\mathbb E[e_x\mid Z]\|^2
 \leq 2\mathbb E\|e_x\|^2\leq4L.
\]
The reverse triangle inequality in $L^2$ gives~\eqref{c4:alg-G3-eq}. For $m_Z=\mathbb E[p_x\mid Z]$ the inequality $\log u\leq u-1$ gives
\[
 D_{\rm KL}(p_x\|m_Z)
 \leq\sum_{y:m_Z(y)>0}\frac{(p_x(y)-m_Z(y))^2}{m_Z(y)} .
\]
After averaging the left-hand side equals $K_A$, hence $V_p\geq\alpha K_A$. Every positive component of $m_Z$ contains at least one positive contribution of a row with conditional weight at least $w_{\min}$; hence the stated bound for $\alpha$. We apply~\eqref{c4:alg-G1}. For $\langle d_q,d_p\rangle\leq0$ and $\|d_p\|\geq\tau$ the square of the difference is at least $\tau^2$; Markov's inequality gives~\eqref{c4:alg-G5}.

Upon expanding the two KL terms the difference of the mean entropies of $p_x$ and $m_Z$ equals $K_A$. The remaining term is $-\mathbb E\langle p_x-m_Z,\log q_x\rangle$, which gives~\eqref{c4:alg-G5a-eq}. For zero components of $m_Z$ the corresponding components of $p_x$ are zero almost surely. The conditional independence of the two samples gives
\[
 \mathbb E\langle p_x-p_{x'},\log q_x-\log q_{x'}\rangle
 =2\mathbb E\langle p_x-m_Z,\log q_x\rangle.
\]
By the nonnegativity of KL this is at least $2(K_A-L)$. The common normalization constant of the logits vanishes in the pairing with a difference of probabilities whose components sum to zero. On the inadmissible mass the modulus of the pairing does not exceed $\sqrt2 M$ per row.

\paragraph{Proofs of Theorems~\ref{c4:alg-E11}, \ref{c4:alg-F9} and Propositions~\ref{c4:alg-H6}, \ref{c4:alg-H9}.}\label{c4:alg-cover-proof}
The decomposition $D=XC+U_D$ gives $WD=WXC+WU_D$. We use the 1-Lipschitz property of softmax and $\|WXC\|_F\leq\|WX\|_F\|C\|_{\rm op}$. For a constant true target within each class the Jensen gap of logsumexp between the means and the actual logits does not exceed the expected risk (the mean prediction has nonnegative KL). The lower bound of the Hessian gives $L_N\geq\mu V_\ell/2$. If a column of $D$ has a nonzero projection outside $\operatorname{im}X$, a linear form annihilating this span but not the column defines a readable direction with nonzero $WD$ and zero $WX$. When the spans are included, the converse is immediate.

The substitution $D=HC_*+U_*$ gives~\eqref{c4:alg-F7}. The quadratic lower bound of the risk on segments from the target gives $\|WH-L^*\|_F^2\leq2L_N/\mu$; hence~\eqref{c4:alg-F8}. If $U_*\ne0$, we find a column $d$ with nonzero $r=(I-HH^+)d$. For a nonzero centered output vector $v$ the matrix $\Delta W=vr^*$ has $\Delta WH=0$, but $\Delta Wd=v\|r\|^2\ne0$. For a free reading this is an admissible change, so $WD$ cannot be zero for all naturally exact readings. For $U_*=0$ the condition $T_*=0$ is necessary and sufficient.

The substitution $D_A=JC+U_A$ and~\eqref{c4:alg-H1-eq} give~\eqref{c4:alg-H4} and~\eqref{c4:alg-H5}. For the necessity in~\eqref{c4:alg-H6-eq} we apply the preceding argument to the complete table $\binom{H_A}{H_B}$ and the columns $\binom{D_A}{0}$. The membership of the column $(d,0)$ in its span is equivalent to the existence of $c$ with $H_Ac=d$, $H_Bc=0$, that is, to the membership of $d$ in the span of $J$. Moreover,~\eqref{c4:alg-H4} requires $T_0=T^*$.

In~\eqref{c4:alg-H9-eq} the common contribution $a_d$ cancels. Every coupling of the physical remainders projects to a coupling of their read values; on a finite catalog every coupling of the read values lifts by conditional sampling of the original remainders within the corresponding fibers, preserving the marginals. This proves the equality of the free minima~\eqref{c4:alg-H10}. Under admissibility constraints such a lift may be impossible. For~\eqref{c4:alg-H11} we apply the triangle inequality in $L^2$ to the difference of the mixed response and the natural response of the donor, estimate the first term by~\eqref{c4:alg-H9-eq} and the Lipschitz property of softmax, and the second by~\eqref{c4:alg-E3}.

\section{Proofs and Limits of Applicability of the Formation Criteria}
\label{c5:appendix}

\subsection{A Finite Causal Profile and Training of All Weights}
\label{c5:witness}

We use the positional and local components of the computation of Definitions~\ref{ltint:p00:f03}, \ref{ltint:p00:f04} and~\ref{ltint:p00:f05} and the finite realization bridge of Theorem~\ref{ltint:p00:src:a11:thm:bridge} under its conditions. Next, the causal profile is constructed separately and the training of all declared weights is verified.

We prove Theorem~\ref{c5:t153}. A single profile is constructed, wide enough
for the finite set of given prefixes. The dimension of the record
and the number of rows needed for interpolation enter its conditions.
This construction explains the possibility of two solutions. It does not estimate
the frequency of their occurrence from a random start.

\begin{lemma}[Writing on a finite set]\label{c5:interpolation}
Let distinct nodes correspond to finite distinct vectors
with a common nonzero anchor coordinate before normalization. Let the local
block admit arbitrary linear forms on the normalized input,
the activation $\operatorname{SiLU}(u)=u/(1+\exp(-u))$, multiplication by
a second linear form and a free output matrix. If the width is at least
the number of nodes, the block can add an arbitrary table of values.
\end{lemma}
\begin{proof}
We choose a form separating the vectors after division by the anchor coordinate.
Only finitely many hyperplanes are forbidden. We order the resulting
numbers $s_1<\cdots<s_m$. We choose the sign of the anchor form positive.
After division by the positive normalizing factor this form takes the values
$q_i>0$, and the separating form takes $q_i s_i$.
We take $t_1<s_1$ and $s_{j-1}<t_j<s_j$ for $j>1$.
For the matrix of hidden responses
\[
 H_{ij}(b)=q_i\operatorname{SiLU}(bq_i(s_i-t_j))/b
\]
as $b\to+\infty$ the limit matrix is triangular with positive diagonal.
Hence for some finite $b$ the matrix is invertible. The factor
$1/b$ can be absorbed into the output weights. We solve the linear system for each
coordinate of the required addition. For coinciding inputs one and the same
record is necessary.
\end{proof}

\begin{proof}[Construction of two configurations]
We take identical causal paths for both computations. The initial symbol
is singled out by a separate coordinate. For zero query and key matrices
the attention weights are equal, and therefore at the position $i$ with numbering starting at zero
the mean of the indicator of the initial symbol equals $1/(i+1)$. Together with the symbol it
distinguishes the pairs ``position, symbol''. The scale of the indicator before averaging can be
set by choosing an input code with the same norm. Local writing by
Lemma~\ref{c5:interpolation} gives separate coordinates for these pairs.
After the subsequent normalization their values at the corresponding nodes can be
chosen nonzero. The carrier of their causal average is the set of pairs
of the prefix. It determines the length and the symbol at each position. We assume
available anchor coordinates, free slots for the indicated records
and width for all distinct inputs of each block.

On the lower prefixes we write $h(x)$, and at the other positions of the path under consideration
zero. Under normalization before the output of values one can obtain a common
small physical scale $s>0$. Indeed, for fixed other
coordinates and a positive addition to the squared norm, the radial function
$v\mapsto v/\sqrt{a+\|v\|^2/d}$ for $a>0$ is invertible near zero.
The number of nodes is finite. We choose one scale and apply the lemma to the preimages
of the record. On the common boundary the moment of the marked group equals
$\mathbb E[shh^\top]=sI_r$. All old keys and values before this record
have zero projection by the condition on individual positions or are
constants. The remaining outputs can be set to zero. In the full cache the
keys and values of both causal heads are preserved, and at the following positions
the computation continues with the same cache.

On the upper row, in the marked group of the mean there is present
$sh(x)/(i+1)$ from exactly one lower position. After the consistent
deletion of all marked copies there is zero there. The separating code of the upper
prefix is preserved. Hence different prefixes are still distinguishable, while the two
regimes of one prefix coincide only for a zero record. The lemma
applies to the union of the nodes of both regimes. We assign on it the two tables
from the proof of Theorem~\ref{c5:t153}, leaving all
previous weights unchanged. If necessary, we add the coordinates of the indicators
of the natural rows. For the last normalization we use the same small
common scale and inverse scaling in the output head.
The weights of realizations of equal width are completed by zero rows.
In the subsequent training all attention, normalization, input,
local block and output head matrices remain parameters.
\end{proof}

\begin{lemma}[Rank on natural prefixes]\label{c5:t149}
If $m-1$ coordinates of values are available for $m$ distinct prefixes of one
type, then in the indicated profile their affine rank may equal $m-1$.
\end{lemma}
\begin{proof}
On the first $m-1$ rows we write distinct vectors of the coordinate basis
at a common nonzero scale, and on the last one zero. Adding a row of ones
gives an invertible square matrix. Identically coinciding states
must first be identified.
\end{proof}

\begin{proposition}[What a nontrivial minor gives]\label{c5:t138}
On a connected open region of a real-analytic profile each
rank of this subsection, for example the affine rank of Lemma~\ref{c5:t149}
and the rank of the map $u\mapsto\mathbb E[uZ_A]$ on $H$ from
Theorem~\ref{c5:t153}, is attained almost everywhere if a witness
with the corresponding nonzero minor is exhibited in the region. For simultaneous
prescription of additional properties their compatibility is required.
\end{proposition}
\begin{proof}
We fix the rows and columns of the minor of the witness. Its determinant is analytic
and nonzero at least at one point. Its zeros have measure zero
\cite[Proposition~0]{c5-mityagin}. A finite union of such exceptions
has measure zero. In particular, for three directions this can be verified
directly. For $a=(d,-d,d)/4$, $v_1=(1,1,-1)$,
$v_2=(1,-1,-1)$ we obtain $\det(a,a+\delta v_1,v_2)=-d\delta$.
For $0<2\delta<d$ a perturbation of each coordinate by at most $\delta$
preserves the strict maximum, which had a margin of at least $d$.
\end{proof}

The rank characterizes the projections of coordinates, and not the possibility of recovering
an invariant record from them without a remainder. Moreover, it may be full
already before training. Even on an analytic region a nonzero scalar
product need not have one sign almost everywhere.

\begin{proof}[Local convergence in Theorem~\ref{c5:t153}]
Let $F(\theta)$ be the natural logits of all rows centered over the vocabulary,
and let $L=\ell\circ F$ be the excess of the cross-entropy over the
risk of the true law. The block of indicators $tI$ with $t>0$ makes it possible, by
variation of the free head, to obtain any centered variation of the
logits. At each solution $DF$ is surjective. Therefore in a sufficiently
small closed ball of radius $R$ we have
$\|(DF)^*u\|\ge s\|u\|$ with $s>0$, and the rank and the strict sign are preserved.

In a row of mass $m$ with prediction $q$ the Hessian of $\ell$ in the direction $v$
gives $m\operatorname{Var}_q(v)$. On centered vectors it is
positive definite. On a compact convex neighborhood of the logits
there is a common lower bound $h>0$. By strong convexity and
maximization of the quadratic function of the distance to the solution
\[
 L\le\|\nabla\ell\|^2/(2h),\qquad
 2cL\le\|\nabla L\|^2,\qquad c=s^2h .
\]
Thus the gradient inequality
of Polyak and {\L}ojasiewicz is obtained locally, cf.~\cite[Sect.~2]{ltint-training-karimi2016}.
Let $H_0>0$ bound the norm of the Hessian of $L$ on the ball.
For a step $\eta>0$ with $\eta H_0,\eta c\le1/2$ from the half-ball the length of the
step does not exceed $\eta H_0R/2\le R/4$. The whole segment remains in the ball.
Integration along the step gives
\[
 L^+\le L-\tfrac12\eta\|\nabla L\|^2\le(1-\eta c)L .
\]
For $V=4\sqrt{L}/\sqrt{2c}$ we have
$V-V^+\ge 2(L-L^+)/\sqrt{2cL}\ge\eta\|\nabla L\|$ for $L>0$.
At zero the motion stops. The condition
$\|\theta_0-\theta_*\|+V(\theta_0)<R/2$ keeps the sequence
in the half-ball by induction, and the sum of the lengths of the tail is bounded by the current $V$.

For the flow, $\dot L=-\|\nabla L\|^2\le-2cL$ and $-\dot V\ge\|\dot\theta\|$
until zero is reached. The same estimate of the length keeps the solution inside the ball
and ensures its continuation. In both cases $V$ tends to zero,
the trajectory is Cauchy and the limit has zero excess and the same sign.
For the two balls we choose the minimum of the admissible steps. Surjectivity
ensures in each neighborhood also an open set of starts
with positive initial excess.
\end{proof}

\begin{remark}[Finite time]\label{c5:finite-time}
For a smooth gradient field on the whole space with $L\ge0$
the energy identity and the Cauchy--Schwarz inequality give
$\|\theta(t)-\theta(0)\|^2\le t(L(0)-L(t))$. In finite time there is no escape
to infinity. The map of the flow to a fixed finite
moment is locally invertible and smooth by uniqueness and the local inverse
flow. Therefore an absolutely continuous initial distribution preserves
absolute continuity. For a finite analytic schedule of steps
with a common factor $b$, nontriviality of the substituted minor at $b=0$
gives, by Fubini's theorem, the conclusion for almost every $b$ on a connected domain
of definition. This is not a statement about limiting weights.
\end{remark}

\subsection{Transfer of the Strict Price Estimate}
\label{c5:chain-appendix}

The general agreement of interventions is given by Definition~\ref{ltint:p00:f12}, and the exact transfer of a change by Theorem~\ref{ltint:p00:f09}. A strict price estimate requires the separate resource contract of Chapter~\ref{c5:chapter}.

\begin{lemma}[Finite chain of operators]\label{c5:resource}
Let at each of a finite number of steps the operators and their derivatives
converge uniformly on a fixed compact set. Each following compact set
contains a neighborhood of positive radius of the image of the preceding
limit step. Then on the first compact set the compositions are defined
starting from a common index and converge together with the first derivatives.
\end{lemma}
\begin{proof}
For a pair of steps $F_n,G_n$, uniform closeness of $F_n$ to $F$ gives
inclusion of the images. In the difference $G_n(F_n)-G(F)$ we add and subtract $G(F_n)$.
The first part is small by uniform convergence, the second by uniform
continuity. For the derivative we likewise compare $DG_n(F_n)$ with $DG(F)$
and use the uniform boundedness of $DF_n$ in the product
$DG_n(F_n)DF_n$. Induction and the maximum of a finite number of indices complete
the proof.
\end{proof}

For the normalization of the mean square with a positive addition $\epsilon$,
physical scale $s$ and dimension $d$ the decoded map
has the form $N(z)=z/\sqrt{1+\alpha\|z\|^2}$, $\alpha=s^2/(d\epsilon)$.
On a ball of radius $R$ we have
\[
 \|N(z)-z\|\le\alpha R^3/2,\qquad
 \|DN(z)-I\|\le3\alpha R^2/2 .
\]
The first estimate follows from $1-(1+t)^{-1/2}\le t/2$; in the second a
term of rank one with norm at most $\alpha R^2$ is added by differentiation.
As $s\to0$ the conditions of the lemma are satisfied for this step. Unchanged smooth
operators satisfy them with zero error.

Let the initial region be a product of convex compact sets, and let the input
tables $Z_n$ converge to $Z$ and lie in this
product from some index on. For interior limit points this follows from the finiteness of the
table. If the limit reader has coordinatewise constants $L_i$,
then for any $\eta>0$ sufficiently late readers have admissible
bounds $L_i+\eta$. Indeed, on the segment of replacement of one coordinate
the derivative of the difference is bounded by $\eta$. Summing over the coordinates,
we obtain a price estimate with these bounds. The norms of the tables and of their projections
converge. For a strict limit inequality we first choose $\eta$,
then a common index. In this way the strict margin is transferred. The exact installation
in Theorem~\ref{c5:t167} requires in addition equality of the given functions for
a specific finite index.

\subsection{How the Observation Is Chosen}\label{c5:context}

Here the necessary properties of distinguishability are collected. In all statements
the observation, the carrier, the types of substitutions and the horizon are given before the comparison
of responses.

\begin{proposition}[Residual observation]\label{c5:t39}
If $R_j=R_{j+1}\circ T_j$ on the region under consideration, then the transition $T_j$
preserves the distances $d(R_j u,R_j v)$ and induces an isometry of the quotient
by equality of responses onto the image in the next quotient. For local
comparison errors in one metric the finite defect is bounded by their sum.
\end{proposition}
\begin{proof}
We substitute the identity in both places of the distance. The quotient is realized
by the image of $R_j$. For inexact identities we apply the triangle inequality
along the actual modified trace. All intermediate responses on it
must be defined.
\end{proof}

\begin{proposition}[Distinction by contexts]\label{c5:t45}
The maximum of the distances of responses over the typed contexts of a finite
problem is the smallest pseudometric bounding from above each
such distance. Its zero means indistinguishability in all these contexts.
\end{proposition}
\begin{proof}
For an inadmissible filling we add an observable response $\bot$ and
extend the metric with a positive separation of this response. The maximum
preserves the triangle inequality. Successive refinement of a finite
partition by responses and transitions increases at each strict change the
number of classes. A stable partition is preserved under composition of contexts
by induction. If the error of each response is at most $e$, equal responses give
a distance at most $2e$, and those separated by a gap $\gamma$ give at least
$\gamma-2e$. For a common threshold $4e<\gamma$ suffices.
\end{proof}

\begin{proposition}[Composition of normalized messages]\label{c5:t99}
For a nonnegative kernel $K$ we denote
$\Phi_K(p)=pK/(pK\mathbf1)$. For positive intermediate and final
masses $\Phi_L(\Phi_K(p))=\Phi_{KL}(p)$.
\end{proposition}
\begin{proof}
As in Proposition~\ref{p01:t31} on fragment operators, substituting the first fraction into the second cancels the intermediate denominator. When two parts of
attention are combined, their local means $u,v$ enter with weights proportional to the
masses $a,b$. For $u=1,v=0$ the masses $(1,1)$ and $(2,1)$ give, respectively,
$1/2$ and $2/3$. Local means are insufficient for such a combination.
\end{proof}

\begin{corollary}[Ambiguity of normalization]\label{c5:t100}
We use Theorem~\ref{p01:t35} on the identification of a fragment operator.
For positive row sums
the identity $\Phi_K=\Phi_L$ on all distributions means either a common
positive scale of the kernels, or one and the same normalized row
in all rows of both kernels.
\end{corollary}
\begin{proof}
At the vertices of the simplex the normalized rows coincide. For two different
rows the check of the midpoint gives the equality of the ratios of their masses.
Coinciding rows are linked through any other one. If all rows are identical,
the masses are arbitrary. It is also sufficient to check the vertices, mixed in a single
proportion $0<\eta<1$ with a common interior distribution, and all their
pairwise midpoints. After multiplying out the denominators a polynomial
of degree at most two is checked. In barycentric coordinates the values at these nodes determine all coefficients. If the midpoints may be chosen adaptively, item~3 of Theorem~\ref{p01:t35} gives the bound $2n-1$ on the number of probes, where $n$ is the number of rows of the kernel. The admissibility of these probes in the language is checked separately.
\end{proof}

\begin{lemma}[Continuation and type]\label{c5:t105}
From Theorem~\ref{p01:t39} on the posterior distribution for an incomplete
manifestation it follows that, for positive mass
of the continuation, the unique possible type is preserved. If the probability
of the type is $1-\varepsilon$, the deviation of the probability of any future event
from the prediction under this type does not exceed $\varepsilon$.
\end{lemma}
\begin{proof}
The joint mass of each type and the extended prefix is not higher than its mass
at the initial prefix. Zero mass remains zero. The second statement
follows from the representation of the law as a mixture over types.
\end{proof}

\begin{lemma}[Simultaneous protection up to the horizon]\label{c5:t106}
Let for a given prefix of positive mass the probability of the type be at least
$1-\varepsilon$. For nested observations the probability of at least one
drop to $1-\delta$ or below up to a finite horizon is at most
$\varepsilon/\delta$ for $\delta>0$.
\end{lemma}
\begin{proof}
As in the maximal estimate of Theorem~\ref{p01:t40}
on the stability of early recognition, we partition the event by the first
drop. On each part the conditional mass of the remaining types is at least
$\delta$. The parts are disjoint, and the total mass of the remaining types is at most
$\varepsilon$. Monotonicity of conditional probabilities is not needed.
\end{proof}

\begin{proposition}[Recognition by tests]\label{c5:t107}
Let nonempty sets of admissible probability vectors of tests of different
types be separated in the max norm by the distance $\gamma$. The vector of conditional
probabilities for the true type must lie in its set, for example
in the convex hull of the vectors of admissible fillings. For a response error
$\eta$ and a type uncertainty $\varepsilon$ the condition
$2(\varepsilon+\eta)<\gamma$ singles out the unique nearest type.
\end{proposition}
\begin{proof}
We apply the geometry of tests from Proposition~\ref{p01:t41}.
By Lemma~\ref{c5:t105} the distance to its own set is at most
$\varepsilon+\eta$. To the others it is at least $\gamma-\varepsilon-\eta$.
\end{proof}

\begin{corollary}[Preservation of recognition]\label{c5:t109}
If $\varepsilon<\delta<1$ and the test conditions with $2(\delta+\eta)<\gamma$
are verified at every attainable prefix up to the horizon, then with probability
at least $1-\varepsilon/\delta$ the type is recognized simultaneously at all
these steps of the observed path.
\end{corollary}
\begin{proof}
We exclude the event of Lemma~\ref{c5:t106} and apply
Proposition~\ref{c5:t107} on the remaining paths.
\end{proof}

\begin{proposition}[At which step the responses diverge]\label{c5:t108}
If two laws of horizon $l\ge1$ differ on an event by $d>0$, then at some step, given a common attainable past, the total variation of the conditional laws is at least
\[
 1-(1-d)^{1/l}\geq d/l.
\]
For an identical first law and $l\ge2$ it suffices to consider the remaining steps with exponent $1/(l-1)$ and, in particular, with the earlier simpler threshold $d/(l-1)$.
\end{proposition}
\begin{proof}
The difference of probabilities of an event does not exceed the total variation of the two laws. Therefore the statement follows directly from the multiplicative estimate and its corollaries in Lemma~\ref{p01:t42}.
\end{proof}

\begin{corollary}[First access to old memory]\label{c5:t110}
Let after the boundary all new symbols, positions and weights be identical,
and let the cross-position connections be exhausted by the marked accesses to memory.
At the first difference in the computation of the new positions, the response
to the old memory differs. A complete substitution of the old memory reproduces the computation of the donor with the same new arguments.
\end{corollary}
\begin{proof}
Before the first difference the query and the new keys and values coincide.
If the old response also coincided, the next result would coincide.
After the complete substitution the same argument by induction gives all steps
of the donor. Identity of the physical carrier does not follow from the recognition of the type.
\end{proof}

\subsection{Rank, Directional Effect and Joint Law}\label{c5:rank-app}

\begin{proposition}[Group intervention]\label{c5:t134}
Let after deletion of the whole independent context group the response be constant
in $c$, both before and after deletion of the group $H$. Then the projection
of the four-term difference of two interventions equals $Q(Y-Y^-)$.
Under transfer to an earlier boundary with a proved projection defect
$\varepsilon_{\rm tr}$ from the lower bound for $j$ one must subtract
$\varepsilon_{\rm tr}$.
\end{proposition}
\begin{proof}
Two terms are annihilated by $P_C^0$, and the scalar product of the error with
a unit vector does not exceed its norm. If $P_HZ=0$, the intervention is
the identity. Under an affine change of coordinates $Z\mapsto AZ+b$ deletion
commutes with the change. For a nonlinear bijection the intervention must be
transferred by conjugation, preserving the observation and the metric.

We refine the estimate for two natural regimes. Let their targets have
projections $\pm QT_1$, and let the errors be at most $E_\pm$. Let the responses have the form
$L_c h_\pm+D+R_\pm$ with a common table $D$, $\|L_c\|\le L$,
$\|R_\pm\|\le\delta_\pm$, and $\|h_\pm-(h_0\pm h_1)\|\le e_\pm$.
Suppose $Q(L_ch_0)=Q(L_ch^-)=0$ and the same form of the deleted response
with a remainder of norm at most $\delta_H$. Averaging of the regimes bounds
$QD$, whence
\[
 \|QY^-\|\le B_H=
 \tfrac12(E_++E_-+L(e_++e_-)+\delta_++\delta_-)+\delta_H .
\]
Under a lower singular bound $s_2$ of the target on $r$ directions,
the addition of squares gives $a\ge\sqrt r\,s_2-E_+$.
For each unit direction separately one obtains $s_2-E_+$.
From these bounds $B_H$ and the transfer defect, uniform in the second
case, are subtracted. For the threshold of one half it suffices to double both subtractions.
Preservation of the lower carrier under the error $e_+$ separately requires a
lower singular bound $s_1$ exceeding it.
\end{proof}

\begin{proposition}[What reading accuracy forces]\label{c5:t152}
Let $X$ be the operator of centered coordinates of the state, let $W$ be the
actual rows of the head, written as columns, and let $T$ be the target
operator with smallest singular value $s>0$. Then
$\|XW-T\|_{\rm op}<s$ implies $\operatorname{rank}X\ge\dim\operatorname{dom}T$.
If the target has a kernel, the statement is applied on the orthogonal complement of the kernel.
\end{proposition}
\begin{proof}
On a unit vector the norm of $XW$ is at least $s-\|XW-T\|_{\rm op}$.
The same argument applies to the united columns of several readings.
If at the input the corresponding projections are zero, the total increment
of the ranks of the accumulated projections over events is at least the attained rank,
since the increments telescope.

Now let $D=X^-$ after deletion, let $T$ have $k$ orthonormal
columns, $QT=0$ and $e=\|DW-T\|_{\rm op}<1$. For the projector $P$
onto the image of $DW$ we have $\|QP\|\le\min(1,e/(1-e))$, since
$\|DWu\|\ge(1-e)\|u\|$ and $\|QDWu\|\le e\|u\|$.
Here and below in this computation the norms are operator norms. Therefore
\[
 \|QD\|\le\|(I-P)D\|+\min(1,e/(1-e))\|D\|.
\]
For $P$ onto the $k$ leading left singular directions of $D$ we put
$\sigma=\|(I-P)D\|$, $\delta=e+\sigma\|W\|$. For $\delta<1$
we apply the same argument to $PDW$ and replace $e$ by
$\delta$ in the right-hand side. Of the available bounds we take the smaller one. For the estimate of $j$ we subtract
from $a$ this bound multiplied by the Hilbert--Schmidt norm of the upper
reader, and under transfer also $\varepsilon_{\rm tr}$.
\end{proof}

\begin{remark}[Passing from the error of the law to the logits]\label{c5:logit}
Let $\Delta$ be the mean Kullback--Leibler divergence of the whole law,
let $\mu_0$ be the smallest mass of a row, and let $p_0>0$ bound from below
the true probabilities of the symbols being compared. For
$\Delta\le2\mu_0(p_0/2)^2$ Pinsker's inequality~\cite{ltint-training-fedotov2003} gives in each row
an error at most $p_0/2$. On the resulting interval the logarithm has
a derivative at most $2/p_0$. For a linear contrast of logarithms with zero
sum of coefficients and sum of moduli at most one, the root-mean-square
error is at most $(2/p_0)\sqrt{\Delta/2}$. For three such columns
with divisors $d,d,j>0$ it must be multiplied by $\sqrt{2/d^2+1/j^2}$
by the estimate of the operator norm through the sum of squares of the columns.
For the difference of two logits the factor equals $4/p_0$ instead of $2/p_0$.
For an arbitrary event consisting of several symbols, the affinity of such reading
requires a separate proof.

Let $M_l$ be the affine span of the coordinates at step $l$ with the constant
included, let $f$ be the required contrast, $f_0=f-P_{M_0}f$.
From $\|w^\top X_m+b-f\|\le e<\|f_0\|$ it follows that
$\|\mathbb E[f_0 X_m]\|\|w\|\ge\|f_0\|(\|f_0\|-e)$ by pairing with $f_0$.
For $e<t<\|f_0\|$ the step after the last exceeding of the threshold $t$
by the distance to $M_l$ is defined without the assumption of monotonicity.
For example, for independent uniform roles $u,v$ with $m$ values,
$\mathbf1_{\{u=v\}}-1/m$ is orthogonal to the functions of one role, and its squared
norm equals $(m-1)/m^2$. For the initial span of all separate functions
the distance for $f=g(\mathbf1_{\{u=v\}})$ equals
$|g(1)-g(0)|\sqrt{m-1}/m$.
\end{remark}

\begin{proposition}[Information about the role]\label{c5:conditional}
Let $S$ be determined by the full input $X$ and the known arguments $C$.
Let, for given $X,C$, the law of the response $Y$ not depend on the additional
code $Z$. If the prediction from $Z,C$ has an excess logarithmic risk
$\Delta$ relative to $H(Y\mid X,C)$, then
\[
 I(S;Z\mid C)\ge I(S;Y\mid C)-\Delta .
\]
\end{proposition}
\begin{proof}
By the chain rule~\cite[Ch.~2]{p01-cover2006}, the difference of the two mutual informations in the right- and left-hand
sides before subtracting $\Delta$ is at most $I(S;Y\mid Z,C)$.
The latter quantity is bounded by
$H(Y\mid Z,C)-H(Y\mid X,C)\le\Delta$ under the indicated conditions.
We repeat the argument including all arguments of bypass branches in the condition
and replacing $Z$ by the transmitted message. Then the necessary
information in precisely this message is estimated.
\end{proof}

\begin{proposition}[Exact lower bound for known distances]
\label{c5:anchors}
On a finite union of natural and modified states we specify
symmetric finite upper bounds on the distances between responses
and compatible constraints on the responses at anchor points. Let the admissible set be nonempty, the constraints
closed, and let the set of admissible responses be bounded at least at one anchor point. We combine the coefficients $d_O$ from Lemma~\ref{c5:r0} with the weights
of the modified rows falling into one argument $p$, obtaining loads $w_p$.
For a fixed natural direction and amplitude the exact lower
bound over admissible responses equals
\[
 a_O-\max_g\sum_p\langle w_p,g(p)\rangle .
\]
\end{proposition}
\begin{proof}
The projector is self-adjoint, and $d_O$ belongs to its image. Therefore
the subtrahend equals the indicated functional. We replace the distance bounds
by shortest paths $d$ without changing the constraints, by the triangle
inequality. Zero distances glue responses together. Finiteness and an anchor
point give boundedness. The maximum is attained by compactness.

In the scalar case, for $\sum_p w_p=0$ and anchor intervals
$[y_p-e_p,y_p+e_p]$, the maximum equals
\[
 \min_{\sigma}\left\{\sum_p\sigma_p y_p+\sum_p|\sigma_p|e_p+
          \operatorname{KR}_d(w-\sigma)\right\}.
\]
By $\operatorname{KR}_d$ we denote the minimal cost of transporting
the positive part of a measure to the negative one with the distance $d$.
The measure $\sigma$ is concentrated on the anchor points and has sum zero.
Indeed, we place nonnegative dual variables on the
directed differences $g(p)-g(q)\le d(p,q)$ and on both bounds of the intervals.
The difference of the last multipliers equals $\sigma_p$, their minimal sum
equals $|\sigma_p|$. The remaining equality of coefficients defines a flow
with divergence $w-\sigma$. The cost of the minimal flow is the cost
of transport with respect to $d$, since paths can be shortened. Finite linear
duality gives equality and attainment. For vector responses
a direct maximum is used.
\end{proof}

\begin{proposition}[Recovery of the joint distribution]\label{c5:t156}
Let the external law in the context $c$ equal $K_c p(x)$, where $p(x)$
is the joint posterior distribution of the roles. Let the operator
$K=(K_c)_c$ in the norm with weights $\nu$ have on the linear span $V$
of differences of attainable $p$ a lower singular bound $\sigma>0$.
Then from the predictions $q$ of mean excess $\Delta$ one recovers
$\widehat p$ with $\mathbb E\|\widehat p-p\|^2\le\Delta/\sigma^2$.
\end{proposition}
\begin{proof}
For probabilities $\|u-v\|_2^2\le2\operatorname{TV}(u,v)^2
\le\operatorname{KL}(u\|v)$. We choose an attainable $p_0$ and apply
$p_0+(K|_V)^\dagger(q-Kp_0)$ followed by projection onto the simplex.
The pseudoinverse has norm at most $1/\sigma$, and the projection does not increase
the error. For zero excess, equality of the full states determining
the responses in all contexts implies equality of $p$.

For the full space of centered functions of $p$, after deletion
there remains $Z^- = Z-\mathbb E[Z\mid p]+\mathbb E Z$.
For its subspace only the declared directions are deleted.
In both cases Theorem~\ref{c5:r-1-5} is applied with the corresponding
remainder. If the modified carrier has diameter $D$ and Lipschitz
constants $L_c$, then $W_1\le D\operatorname{TV}$ by the maximal
coupling. Pinsker's inequality after averaging gives
$\|Q_H Y^-\|\le D\|L\|_\nu\sqrt{I(p;Z^-)/2}$ in natural units.
Under transfer the defect from Proposition~\ref{c5:t134} is also subtracted.
\end{proof}

\begin{remark}[Exact prediction with different remainders]\label{c5:lambda}
We take independent equiprobable symbols $s,t,c$.
For $p_s=1/2+s/4$, $d_+=2$, $d_-=1$ we put
\[
 Z=(p_s,td_s),\qquad
 G_c(z)=c\big[4(1-\lambda)(z_1-1/2)+\lambda(2z_2^2-5)/3\big].
\]
The natural response equals $cs$ for any $\lambda$. After deletion of the
difference of the means it equals $\lambda cs$. Therefore
$\rho_Y(\varnothing)=|\lambda|$ and $j_Y=1-\lambda$.
For the second coordinate $\overline W_1=1/2$. Half of the mass is transported
by one unit without change of sign, and the modulus function gives the same lower bound.
On the segment $[-2,2]$ the extreme slopes of the quadratic term equal
$\pm8|\lambda|/3$. A constant slope does not decrease their maximal modulus,
and the term common to the contexts vanishes in the half-difference. Therefore the estimate
of Theorem~\ref{c5:r-1-5} on this segment equals $4|\lambda|/3$.
\end{remark}

\begin{proposition}[Cost of substitution in logarithmic risk]\label{c5:t157}
For a given argument of the bypass branch $b$ we choose independently a recipient $h$
and a donor $k$ with common weights $w_h$. Let the complete compatible replacement
reproduce the natural response of the donor, let the natural predictions be exact
and let the laws $p_h$ be positive on a common carrier. For
$\bar p=\sum_h w_hp_h$ the increase of the conditional risk equals
\begin{align*}
 \sum_{h,k}w_hw_k\operatorname{KL}(p_h\|p_k)
 &=\sum_h w_h\operatorname{KL}(p_h\|\bar p)\\
 &\quad+\sum_k w_k\operatorname{KL}(\bar p\|p_k).
\end{align*}
\end{proposition}
\begin{proof}
We decompose the logarithm of the ratio through $\bar p$ and sum.
After averaging over $b$ the first part is the conditional mutual information. The second has the reverse
order of laws in the divergence and corresponds to the conditional form of \emph{lautum information}
\cite{c5-lautum}.
For successive refinements taken as marginals of one law,
its increments telescope from a common zero step.
For positive information there is a distinguishing pair of positive
mass. A nonzero change of the response does not determine the sign of $j$.
\end{proof}

\subsection{Two Finite Examples and Their Scope}
\label{c5:examples}

A communication constraint for a one-layer transformer in the induction
problem is studied in~\cite[Theorem~1]{c5-sanford}. Earlier
estimates of the same kind via communication complexity were obtained for
a one-layer transformer in~\cite[Theorem~4]{c5-sanford2023} and for
composition of functions in~\cite[Theorem~1]{c5-peng}. We use
a related encoding technique and Fano's bound for a binary error
\cite[Ch.~2]{p01-cover2006}. The first example separates joint reading of two roles from two separate
accesses to memory. The second shows training on a previously chosen
family of probabilistic trees. Neither of them replaces the conditions of
Theorem~\ref{c5:sk2}.

\begin{definition}[Language of the Table]\label{c5:t94}
For $n\ge2$ we choose $m=n^2$ independent equiprobable bits $B_{uv}$.
The names $a_u$, the intermediate objects $p_{uv}$ and the two objects $y_0,y_1$
are distinct. The relation $b_v$ sends $a_u$ to the unique $p_{uv}$,
the relation $E$ sends it to $y_{B_{uv}}$. A description through these two roles
is thereby unambiguous. We list the $m$ propositions in lexicographic
order, joining them by a conjunction. In the concluding proposition the roles $u,v$
are chosen uniformly and independently. The response coincides with $B_{uv}$
with probability $3/4$ and is opposite with probability $1/4$.
\end{definition}

The mass of a text under an unambiguous lexical code equals $2^{-m}n^{-2}$
multiplied by the corresponding probability of the response. Summation first
over the response, then over the pair and the table gives one. For a record of fourteen
words per proposition, $15m+14$ words are required, depth at least $m+1$,
and a sufficient vocabulary and number of description levels, including the two connections.
The start and end symbols are counted separately. In the estimate of the full risk
the predictable positions are also counted.

\begin{lemma}[What must be transmitted across the memory boundary]\label{c5:t96}
In each attention access it suffices to transmit, for a nonempty old part, the
logarithm of the mass $\ell$ and the normalized mean of values $v$. For a new
part with data $\ell',v'$ the response equals
$\sigma(\ell-\ell')v+(1-\sigma(\ell-\ell'))v'$, where
$\sigma(t)=1/(1+\exp(-t))$.
\end{lemma}
\begin{proof}
We divide the numerator and denominator of the normalized mean by the total
mass. Such a division of numerator and denominator is used
in~\cite[proof of Theorem~1, formula~(4)]{c5-peng}. For an empty
part we use the other one entirely. Having transmitted such data
at each crossing of the boundary together with all other live arguments, we recover
by induction the new queries, states and the last logit. For values
of dimension $d_v$ a region of dimension $d_v+1$ is covered. On a ball
of radius $R$ it suffices to have $(1+2R/\epsilon)^{d_v+1}$ points of radius
$\epsilon$, by comparing the volumes of disjoint balls of radius
$\epsilon/2$ around a maximal separated set.
\end{proof}

\begin{theorem}[Price of separate responses]\label{c5:t95}
Let an exact or covering code of all responses of the port $j$ to one
argument cost $c_j$ bits, and let recovery from all ports change the
logarithm of the ratio of two probabilities by less than $\gamma$, where
$0<\gamma<\ln3$. Let in each world each of the $J$ ports depend
on only one role or be constant. Then for
$C_{\rm sep}=J\log_2 3+n\sum_j c_j<m$ the excess risk of the last
response satisfies
\[
 \Delta\ge d_\gamma h_2^{-1}(1-C_{\rm sep}/m),\qquad
 d_\gamma=\ell(\gamma)-\ell(\ln3),\qquad
 \ell(z)=\ln(1+\exp z)-3z/4.
\]
Here $h_2$ is the binary entropy in bits, inverted on $[0,1/2]$.
For a fixed choice of roles the code of the choice is not required and the
actual number of arguments is counted.
\end{theorem}
\begin{proof}
For $t=2B_{uv}-1$ and $a=\log(q_1/q_0)$ the loss equals
$\ell(ta)-\ln(q_0+q_1)$. The event $ta\le\gamma$ costs at least
$d_\gamma>0$ above the optimum, since the minimum of $\ell$ is attained
at $\ln3$. Therefore the sign of the recovered logit errs with probability
at most $\Delta/d_\gamma$. In each world we store the choice of the role for each
port and all its responses, spending at most $C_{\rm sep}$ bits.
For a mean error $e$ the conditional entropy of the table given the code is at most
$\sum_{uv}h_2(e_{uv})\le m h_2(e)$, since knowledge of the estimate leaves
only the bit of error. Subtraction from $m$ gives the result. For $e\ge1/2$
the required lower bound follows directly from $\Delta\ge d_\gamma e$.
\end{proof}

\begin{corollary}[Joint distinction]\label{c5:t97}
A strictly smaller excess requires some world and port whose response
is not determined by either of the roles separately. If the whole dependence
on the pair for fixed memory passes through the actual query,
then the query is also not determined by one role. Any admissible simultaneous
replacement by fully separate responses with the same bounds on the code and
on stability strictly worsens the risk of the given response.
\end{corollary}
\begin{proof}
Otherwise Theorem~\ref{c5:t95} is applicable to the original or the replaced
computation. For the query we use the closedness of dependence on one
role under composition with a function for fixed memory.
\end{proof}

\begin{proposition}[How many queries must be distinguished]\label{c5:t150}
Let for each attained history $T_{<j}$ the queries be united
if they give one response in all worlds compatible with the history.
We denote the number of classes by $N_j(T_{<j})$. Then for an error
of recovery of the bits $e$ it is required that
\[
 \sum_j c_j\mathbb E N_j(T_{<j})\ge m(1-h_2(e)).
\]
\end{proposition}
\begin{proof}
Conditionally on each history of positive mass it suffices to store the
response of one representative of each class. We add the conditional entropies
by the chain rule and repeat the lower estimate of the preceding proof.

For real-valued messages, instead of exact histories we construct histories of codes.
Let $A_{j l}$ bound the influence of an earlier message error on the query,
$M_j$ bound the influence of the query error on the response, and $L_j$ bound
the influence of the message error on the final logit. We choose the radii in the reverse
order so that
\[
 \sum_j L_j\epsilon_j<\gamma,\qquad
 M_j\sum_{l<j} A_{j l}\epsilon_l\le\epsilon_j/8 .
\]
On the common region of all recovered queries the error of the response due to their
rearrangement then does not exceed $\epsilon_j/8$. We cover the queries
in the maximum of distances of responses over compatible worlds and encode the responses
of the representatives, allotting to each of these two errors at most
$\epsilon_j/4$. By induction the total error of the given port is below
$\epsilon_j$. The entropy argument is preserved for the number of representatives
and the error of the sign of the recovered logit. The code serves the proof
of the bound; physical rounding of the messages is not assumed.
\end{proof}

\begin{proposition}[Merging of addresses]\label{c5:t151}
For a fixed attained history $t$ let $k$ addresses from $I$
be merged at step $j$. Then
\[
 H(B_I\mid t)\le c_j+k\sum_{l>j}c_l+\sum_{s\in I} h_2(e_s(t)).
\]
\end{proposition}
\begin{proof}
We store the first response once, and each later response once
per address. The conditional entropy of the errors is added to the price. At the last
port the later sum is empty. For two addresses a strict violation of the bound
excludes merging.

We clarify what is measured by replacing the last response $A_s$ by the response $A_{s'}$.
For the same history, capacity $c_J$ and error $e_{s'}$ the chain rule gives
\begin{align*}
 I(B_s;A_{s'}\mid t)&\le I(B_s;B_{s'}\mid t)+H(A_{s'}\mid B_{s'},t)\\
 &\le I(B_s;B_{s'}\mid t)+c_J-H(B_{s'}\mid t)+h_2(e_{s'})=:D .
\end{align*}
Let $B_s$ be conditionally equiprobable, $|g_s|\le M$, and let the original reading
$g_s(A_s)$ approximate the sign $2B_s-1$ with error $\varepsilon$ in $L^2$.
The original pairing with the sign is at least $1-\varepsilon$. For the replacement
it is at most $M\sqrt{2\ln(2)D}$ in modulus, by Pinsker's inequality
for the joint law and the product of marginals. The factor $\ln2$
converts bits to natural units. If the information is estimated for
the code, then for a proved reading defect $\delta$ on the replacement, there is
added $\delta$ to the right-hand side. Here the response of the reader is replaced with
the other arguments fixed. This is a different experiment from deletion of a projection.
\end{proof}

\begin{proposition}[Two attention blocks]\label{c5:t98}
For a given error $\eta>0$ on the language of the table a two-block
profile suffices, with fixed absolute positional features,
a positive addition in the normalization, a free head and a local
block with multiplication. For fixed $\eta,\gamma$ the covering budget
for the comparison of separate responses is of order $O(n\log^2 n)$.
\end{proposition}
\begin{proof}
We encode the roles by distinct symbol words of length
$\lceil\log_2 n\rceil$. At the positions of the table responses the pairs of addresses
are known in advance. At two places of the query the positions of the roles are known, the roles themselves
arrive only with the tokens. Two heads of the first block at the reading position
select these places. With a score advantage $A$ and length $N$ the mass leakage
of each head is at most $N\exp(-A)$. The second block matches
a pair of codes with addresses by the dot product. For an ideal pair the
advantage over any other address is at least two. It suffices to
choose $A$ so that the error of each dot product is less than
$1/2$, and to exclude positions outside the table by a finite negative shift of
their scores. Scaling the scores in the second block with the remaining gap
of one makes the error of reading the sign arbitrarily small.

At the last position we apply to the sign the factor
\[
  \operatorname{SiLU}(i)/\operatorname{SiLU}(1),
\]
where $i$ equals one at the reading position and zero at the others.
The difference of the two output
logits equals the read sign multiplied by $\ln3$. At the other
positions the individual features of the schedule give equal logits for the admissible
equiprobable variants or a single expected symbol, including the end
of the text. A penalty $M$ is assigned to the remaining symbols. Their total contribution
to the loss is at most $N|\Sigma|\exp(-M)$. By increasing the three finite
parameters we make the sum of errors less than $\eta/2$, using the boundedness of the
derivative of the logarithmic loss with respect to the logits.

For a fixed accuracy the length is polynomial in $n$, the number of heads
is constant, the working dimensions are of order $\log n$. The indicated scales can be
taken of order $\log(n/\eta)$, taking the length of the codes into account. On a unit
neighborhood of the reference states all norms and derivatives are bounded
by polynomials in $n$ for fixed $\eta$. In particular, the derivative of
the normalized exponential map is the covariance
matrix of indicators with norm at most one. By the normalization estimate
of Appendix~\ref{c5:chain-appendix}, at each of the finite number of
steps the error is at most a polynomial multiplied by $s^2$. We choose an inverse
polynomial scale $s$ with a margin for all positions and with total
error less than $\eta/2$. The recovered queries also remain
in the indicated regions for inverse polynomial radii of the coverings.
By Lemma~\ref{c5:t96} each of a constant number of ports requires
$O(\log^2 n)$ bits per argument. Substitution into the price of separate responses
gives the stated order. Now for $\eta<d_\gamma/4$ a sufficiently
large $n$ ensures $C_{\rm sep}<m(1-h_2(1/4))$.
Then even the full excess of the constructed model is less than the lower bound
for the single last response of the separate class.
\end{proof}

\begin{proposition}[Training in a finite class of trees]\label{c5:t159}
Let for the candidates of a finite set of binary trees the distance
matrices between labeled leaves be distinct, and let there be a common pair of
leaves at distance two. The root symbol is equiprobable. On each edge
the symbol $s$ generates $t$ with probability $(1+\rho st)/2$ independently
of the other branches given the parent. A leaf chooses one of $m\ge2$
synonyms of its symbol uniformly. Let $0<\rho_*\le R<1$.
Under the risk-based selection on a grid described below, the topology almost surely
stabilizes at the true one, the parameter converges to $\rho_*$, and the excess
risk tends to zero.
\end{proposition}
\begin{proof}
We use the additivity of information distances in a tree
\cite[Proposition~3]{c5-choi} in the following special form.
The correlation of a pair of symbols equals $\rho^{d(i,j)}$ by conditional averaging
along the path. The common pair determines $\rho_*$ as the positive square
root. The remaining pairs determine the distances and thereby the topology.

Let $a,b$ be the normalized likelihood differences of the child branches,
and $u$ the mean symbol of the parent from external data. Multiplication of two
conditional likelihoods and normalization give the upward and downward messages
of the sum-product algorithm~\cite{p01-kschischang2001}
\[
 \Phi(a,b)=\frac{\rho(a+b)}{1+\rho^2ab},\qquad
 \Psi(u,b)=\frac{\rho(u+\rho b)}{1+\rho ub}.
\]
For an unseen leaf the initial difference is zero. The predicted word
of the symbol $s$ at the leaf $j$ has probability $(1+s u_j)/(2m)$.
For $\rho>0$ the derivative of $\Phi$ with respect to $a$ equals
$\rho(1-\rho^2b^2)/(1+\rho^2ab)^2>0$, and the derivative of $\Psi$ with respect to $b$
equals $\rho^2(1-u^2)/(1+\rho ub)^2>0$ for $|u|<1$.
The derivative with respect to $u$ is also positive. Therefore the message of a completed
branch acts along the path to the next predicted leaf.

Before the observation of independent texts we choose for each sample size
$n$ a grid $\rho_k=Rk/(n+1)$, $0\le k\le n+1$, and one profile common to the given
grid, with identity normalization and rectified linear
activation. On finite tables the messages can be written exactly.
For this we encode distinguishable arguments by distinct scalars and
interpolate each coordinate by a piecewise-linear function, representing the changes of its
slope through $(x-t)_+$. Positional masks and separate coordinates
transmit the inputs from earlier positions. We include in the profile on the same
grid the arguments of the verified readings. We condition the selection on the preservation of these
readings and on a uniform-over-texts error of the full negative
log-probability of at most $1/(n+1)$. The profile may depend
on $n$. Words outside the carrier are suppressed by a finite penalty within this tolerance.

We choose the minimum of the empirical loss. The frequencies of a finite set of texts
converge simultaneously almost surely. The logarithms of the probabilities, true for the candidates,
are uniformly bounded on the compact set $\rho\in[0,R]$. Therefore
convergence of the empirical losses to the expected ones is uniform. The grids approximate
the true parameter, and outside each of its neighborhoods and on other topologies
the continuous excess has a positive minimum by identifiability.
This proves convergence of the selection. The error $1/(n+1)$ transfers
convergence of the risk to actual models of the same sequence.
The conclusion refers to completed nodes with a next leaf and to selection on
the grid. It does not give recovery of the hidden symbol of each text.
\end{proof}

\subsection{Joint Resource and Natural Acquisition}\label{c5:alg-resource-proof}
In Proposition~\ref{c5:alg-C7} the kernel of the stacked map is the intersection
of the kernels. Its orthogonal complement equals the sum of the images of the adjoint
maps. For $v$ in the image of $J$ the vector $J^*(JJ^*)^+v$ is a
preimage orthogonal to the kernel, hence of minimal norm.
The square of its norm is obtained from the Moore--Penrose identity.
For a two-factor rearrangement $T=L\Sigma R^*$ we put
$D=L\Sigma^{1/2}$, $H=\Sigma^{1/2}R^*$, $V'=HX^+$;
from $\ker X\subseteq\ker T=\ker H$ we have $V'X=H$.
Embedding the factors in $m$ coordinates leaves $m-k$ free.
For a nonzero signal $Gb$ on a preserving direction $b$
we take $a=-Gb/\|Gb\|$ and free factors of scale $\sqrt t$.
For an $L$-Lipschitz gradient and an admissible segment up to
$t=\|Gb\|/L$ the gain is at least $\|Gb\|^2/(2L)$.
The rank gives a lower bound on the width; the mere presence of a kernel does not guarantee
realizability of such a rearrangement.

\subsection{Accessibility of the Natural Correction and Variability}\label{c5:alg-learning-proof}
A quadratic lower bound of the risk relative to the stationary
support and convexity give two estimates on $d$ of Theorem~\ref{c5:rr-H}.
Substitution of the preimage and the Cauchy inequality give
$L_Z\leq\|g\|\sqrt{KL_Z}$; for an approximate preimage there is added
$\epsilon\|z\|\sqrt{L_Z}$. For an independent reader with table
$H$ the conditions $S_Z\subseteq E=\operatorname{row}H$ and
$P_ZE\subseteq E$ are sufficient, where $S_Z$ is the space of weighted
class indicators of the labeled sample, and $P_Z$ is the mask of the labeled sample.
Then all rows of $d$ belong to $E$ and $\Delta W=dH^+$;
in the approximate case the distance to $E$ is estimated through
$\|(I-P_E)P_{S_Z+P_ZE}\|$. For eliminating variability only,
$(P_Z-P_{S_Z})E\subseteq E$ suffices.
In the general contract the full Jacobian is verified, and not only
the formal space of inputs.
For~\eqref{c5:rr-N} convexity and the lower curvature give
$L_Z\leq\|z_Z\|^2/\mu$; we then apply the lower bound of $A_Z^*$,
Taylor's formula and $b_t\|g_Z\|\leq
(1-\rho)\|g_Z\|^2/2+b_t^2/(2(1-\rho))$.
For $b_t\to0$ and a vanishing remainder, contraction also gives $L_Z\to0$,
but not necessarily summability.

In~\eqref{c5:rr-G} the difference of logsumexp relative to the mean
logit is a Bregman difference; its linear part cancels
under averaging, and it equals $D_{\rm KL}(q_s^g\|q_x)$.
This is an exact identity, including for zero components of $p_s$,
and not a decomposition by the arithmetic mean of the probabilities.
Integration of the Hessian gives~\eqref{c5:alg-E4}.
Further, $DR[u]=\langle z,Au\rangle\leq-\mu V_\ell+
\epsilon\|z\|\sqrt{V_\ell}$; we apply Cauchy. The inequality
$V_N\leq V_\ell$ follows from the minimality of the arithmetic mean
and the unit Lipschitz property of the softmax.
In Theorem~\ref{c5:alg-E8} every admissible $\Delta W$ has
$\Delta W=\Delta WP$. Consequently $\Delta WX=\Delta WK$
vanishes after multiplication by $I-P_K$.
An orthogonal decomposition in the Frobenius norm gives the lower bound
$\rho^2$, and the indicated competitor removes exactly $WXP_K$.
By convexity $R(W)-R(W')\leq\|g_W\|\|K^+\|\sqrt{V_\ell}$.
Preservation of the means and the external readings leaves in the difference of risks
only the difference of Jensen gaps. The lower and upper bounds
of the Hessian give $\mu V_\ell/2\leq \rho^2/2+
\|g_W\|\|K^+\|\sqrt{V_\ell}$. Solution of the quadratic inequality
gives~\eqref{c5:alg-E9}.

For a natural anchor $a_m=\sum_x\lambda_xa_x+r_m$,
$\sum_x\lambda_x=1$ with a common true signature $s$ and finite
target logits $l_s^*$ the same reader satisfies
\[
 \|l_m-l_s^*\|\leq
 \sqrt{(2L_Z/\mu)\sum_x\lambda_x^2/w_x}+\|Wr_m\|.
\]
This is the weighted Cauchy inequality, and not a requirement of positivity
of the coefficients. Let $H_N$ and $H_M$ be the tables of the full inputs of the reader on the natural rows and on the anchors, let $L_N$ and $L_M$ be the tables of its actual logits on them, and let $L_N^*$ and $L_M^*$ be the tables of the target logits. Here $L_N$ is a table, and not the excess of the risk of Definition~\ref{c4:r-natural-risk}. For a full anchor, that is, when $H_M=H_N C$ and $L_M^*=L_N^*C$,
the exact equality of errors $(L_M-L_M^*)=(L_N-L_N^*)C$ holds; with weight matrices
$\Omega_M,\Omega_N$ the factor of the estimate equals
$\|\Omega_N^{-1/2}C\Omega_M^{1/2}\|_{\rm op}$.
The gauge of the target and the fact that the reader is actually the same are verified
separately. If all old linear readings are collected in $O$,
the equality of their results within a class implies
$N=\operatorname{span}\{a_x-a_y:S(x)=S(y)\}\subseteq\ker O$.
For incomplete coincidence and pairwise inverse separation $\gamma_c$
of the reader $F_c$ we have
\[
 \|O_c(a_x-a_y)\|\leq
 \big(\|F_c(O_ca_x,r_x)-F_c(O_ca_y,r_y)\|
 +L_c^R\|r_x-r_y\|\big)/\gamma_c .
\]
Let the columns of the table $D_N$ be within-class differences that span $N$, and let $P_N$ be the orthogonal projector onto $N$. Here $D_N$ is a table, and not the quadratic error of Definition~\ref{c4:r-natural-risk}. Then
$\|OP_N\|\leq\|OD_N\|/\sigma_{\min}^+(D_N)$.
This is a control of the actually readable reserve, and not a proof of
the possibility of releasing an element.

\subsection{Dynamics of Formation and Rotation of the Space}\label{c5:alg-birth-proof}
In the singular bases of $H$ the nonzero block $\Sigma$ is separated
from the zero one. Elimination of the off-diagonal blocks by means of
two triangular transformations with norms and norms of inverses
$1+O(\delta)$ gives the lower Schur block
$\delta Q_L B Q_E+o(\delta)$; with a remainder $O(\delta^2)$
the accuracy is also $O(\delta^2)$. Weyl's inequality gives
Proposition~\ref{c5:rr-K}; for $N_S+N_R$ it is applied as well.
To approximate $v\in K_0$ we choose $u\in L^\perp$ with
$N_S^*u=Q_Ev$, $\|u\|\leq\|v\|/s$.
In $H_\delta^*u/\delta$ we subtract the old component $P_EB^*u$
through a bounded preimage in $H^*$, and then add $P_Ev$
in the same way. The error is at most $\|N_R\|\|u\|+o(1)$;
the preimages are uniform on the finite-dimensional unit ball,
the norm of the new coefficient is at most $1/(\delta s)+O(1)$.
For full row rank we differentiate
$H^*(HH^*)^{-1}H$ and obtain~\eqref{c5:rr-L}.
The formula for the trace is obtained by linearity of the trace.
In the class decomposition
$z_S=\sum_s\sqrt{w_s}\bar e_s u_s^*$,
$u_s$ is the normalized weighted class indicator.
Repetition strengthens the signal only for a consistent action
$DH A^*$.

For~\eqref{c5:rr-M} on a small actual ball
$\theta_i-\theta_0=-i\eta g_0+O((i\eta)^2)$,
$g_i=g_0-i\eta Dg_0[g_0]+O((i\eta)^2)$.
Summation gives a uniform remainder $O(\tau^3)$.
If $g_{\psi,0}=0$ and $g_{W,0}\ne0$, the leading term
$H(\psi_n)-H_0$ equals
$\binom n2\eta^2 J D_Wg_{\psi,0}[g_{W,0}]$.
For $W_0=0$ we have $g_W=z_0H_0^*$,
$g_\psi=J^*(W^*z)$, and the indicated expression is of second order.
For the class and remainder parts of $z$ the norm of the remainder
$H z^*z$ relative to $H z_S^*z_S$ is at most
$\|H\|(2\|z_S\|_F\|z_R\|_F+\|z_R\|_F^2)$.
For $J_x=D_\psi a_x$ we put
$K_{x,s}=\sum_{y:S(y)=s}w_yJ_xJ_y^*$.
On a class input $V=(\sqrt{w_y}v_{S(y)})_y$
we have $(JJ^*V)_x=\sqrt{w_x}\sum_sK_{x,s}v_s$.
Equality of these matrices within a class is sufficient for preservation of the
class space. The norm of the leakage is at most
$(\sum_xw_x\sum_s\|K_{x,s}-\bar K_{S(x),s}\|^2/w_s)^{1/2}$
by the weighted Cauchy inequality. Nothing is assumed about typical
initialization or a universal order of training of layers.

\subsection{Rank Constraint and Actual Invariance}\label{c5:alg-tight-proof}
By the low-rank approximation theorem
$\|T-T_*\|_F^2\geq\sum_{j>m}\sigma_j(T_*)^2$.
If $L_Z<w_{\min}p_{\min}^2/8$, Pinsker's inequality ensures
$q_{xc,k}\geq p_{\min}/2$; the logarithm is Lipschitz with constant
$2/p_{\min}$. Centering contracts the norm, therefore
$\|T-T_*\|_F^2\leq8L_Z/(w_{\min}p_{\min}^2)$.
This proves~\eqref{c5:rr-T1} without global boundedness of the logits.
For $T=T_*$ the rank of the remainder equals $k-r$ by projecting
$\operatorname{row}H$ onto $S_*^\perp$.
For a small error Weyl gives rank $r$;
$TT^*\preceq\|H\|^2O_HO_H^*$ on the common image,
$O_H=O|_{\operatorname{im}H}$. This is the first estimate of
\eqref{c5:rr-T3}; the second follows from
$O_HH(I-P_{S_*})=(T-T_*)(I-P_{S_*})$.
For two rows of one class the difference $a_x-a_y$ does not exceed
$\sqrt2\|H(I-P_{S_*})\|_F$; for different classes with a gap
$\Delta_*$ the lower bound is $(\Delta_*-\sqrt2\varepsilon)/\|O\|$.
For independent roles $H|_{S_*}$ is injective;
the actual readers of the role $j$ annihilate $L_i$ for $i\ne j$.
If the projector replacement is admissible, its exact result equals the
representation of the natural mixed row. For a small error
$\|Q_i\|\leq\|H\|\|O\|/(\sigma_*-\varepsilon)$,
$a_x=\bar a+\sum_i h_i(x_i)+e_x$,
$\max\|e_x\|\leq\|H(I-P_{S_*})\|_F$.
The error of one replacement is at most $(2+2\|Q_i\|)\max\|e_x\|$.
For recursion, preservation of the complete live boundary (Definition~\ref{ltint:p00:boundary}),
admissibility and uniform sensitivity of the continuations are needed.

For the tangent acquisition of rank
$Q_LT_*Q_E=Q_L(T_*-T)T_*^+(T_*-T)Q_E$,
whence the quadratic estimate of $N$.
By convexity $\langle z,d\rangle\leq-L_Z$,
$\|z\|\leq M\|d\|$, $\|d\|^2\leq2L_Z/\mu$;
hence $\langle z,d-N\rangle\leq-L_Z/2$.
We apply Cauchy to the preimage. For a tangent $K$ with
$Q_LKQ_E=0$ and full rank of the factors,
$\Delta H=O^+K$, $\Delta O=Q_LKH^+$ give
$O\Delta H+\Delta OH=K$; the mean component is realized separately.
This is a sufficient physical contract given an accessible bounded
preimage of joint changes. The initial error and the total
nonnegative remainders must keep the trajectory in a region of
small error, otherwise the local estimate does not apply.

In Proposition~\ref{c5:rr-W} the balance of the weights cancels
the linear terms of $p_{sc}$ and $\bar q_{sc}$ in the summation.
Integration of the Hessian gives $-\mu V$.
Under imbalance the weighted Cauchy inequality bounds the additional term
$\beta\sqrt{\widehat V}$. A sufficient accessibility condition for
the producer $A=V_0X$ is that the rows $-A+\bar A$ belong to
the row space of $X$; then
$\Delta V_0=(-A+\bar A)X^+$ when all uses are taken into account.
For a nonlinear reader the Hessian of the class risk
$\phi_s=\sum_cv_{s,c}D_{\rm KL}(p_{s,c}\|\operatorname{softmax}\ell_c)$
equals
\[
 D^2\phi_s[u,u]=\sum_cv_{s,c}(D\ell_cu)^*S_c(D\ell_cu)
 +\sum_cv_{s,c}\langle q_c-p_{s,c},D^2\ell_c[u,u]\rangle,
 \quad S_c=\operatorname{diag}(q_c)-q_cq_c^* .
\]
The first part is at least $\mu\sigma^2\|u\|^2$,
the second is at most $B_sM_s\|u\|^2$ in modulus.
Subtracting the gradient on average and integrating over the admissible
segments give the stated estimate.

\subsection{Joint Price Contract}\label{c5:alg-price-proof}
We put $d(x)=L_RR(x)$, $g(x)=Y^-(x)$,
$s(x,y)=\|d(x)-d(y)\|^2-\|g(x)-g(y)\|^2\geq0$.
For an independent statistical choice of $x,y$ by $\mu$,
orthogonality $P_Hd=0$ and centeredness of $h_j$
\[
 \mathbb E[ks]=2\|P_Hg\|^2,\qquad
 \mathbb E[s]=2(B^2-\operatorname{Var}_\mu g).
\]
Since $s(x,x)=0$, we obtain
$\|P_Hg\|^2\leq M(B^2-\|P_Hg\|^2)$.
The orthogonal projection over the contexts contracts the norm;
$\|Q(Y-Y^-)\|\leq b$ gives
$a\leq b+\alpha B$.
For an analytic mean over natural $j(t)$, Jensen gives
$\mathbb E_{x,t}L_J^2\|J(x)-j(t)\|^2=2b^2$ as an upper
bound of the squared difference, and the remaining pairwise estimate
is preserved under averaging.
For an arbitrary $\lambda$ we expand
$\sum\lambda_{xy}\|R(x)-R(y)\|^2$:
the form $L_\lambda$ is obtained.
Weighting and contraction onto $P_\perp$ give its maximal
coefficient $\kappa$; for several donors we sum
over the direct sum of once-counted blocks and take the maximum
of their coefficients. The triangle inequality in $L^2$ gives~\eqref{c5:alg-I16}.

\section{Actual Attention and Semantic Invariants}
\label{p06:appendix}

This appendix refines the application of the twelve operator families to a given semantic signature, and also treats the measure factor of the cache, a conditional quantitative estimate and the limit of coincidence of the laws of removed records.

\subsection{Selection in the twelve families of operator invariants}

For each event and actual context, denote by $D_h>0$ the denominator of the head $h$, by $N_h$ its vector numerator over the permitted positions, and by $O_h$ the corresponding block of the common linear output map. For identical output maps, equality of the total contribution of two traces is checked by the condition
\[
 \sum_h O_h(N_h/D_h-N'_h/D'_h)=0.
\]
For a single head before the output map it is equivalent to $N_hD'_h=N'_hD_h$. After an irreversible merging, the requirement of componentwise equalities would be too strong. For a varying bias or a nonlinear merging, the actual operator as a whole is used. Joint permitted probes with identical remaining inputs are compared.

We apply Theorem~\ref{p03b:b2-5} and Proposition~\ref{ltint:p06:g6-17} on a single labeled domain of each family. If the object of comparison is an entire table, a point denotes the whole table with its probes, and not a separate token. Let
\[
 D_0=\ker C_R\cap\ker C_P,\qquad
 \kappa(I)=[\,\cdot\,]_{K_I\vee K_R\vee K_P}.
\]
Here $C_R,C_P$ are the matrices of differences on pairs with equal reads and signatures, and $I$ is the complete structural classifier in the corresponding domain. By functions of $\kappa$ we understand the functions of the class $\kappa(I)$ in the declared class of functions. The notation $B$ below denotes the actual linear map of the read.

\paragraph*{1. Channel structures.}\label{ltint:p06:g6-37}
Linear, orthogonal, conformal, discrete or affine replacements are admissible, each in its own class. For the linear and affine hulls we take the intersection with $D_0$. For the complete classifier we take the functions of $\kappa$ of the kernel of the table, the Gram matrix, its normalized form, the corresponding multisets of rows, or the kernel of support differences. The zero orbit is singled out separately under normalization. The quadratic case is treated below.

\paragraph*{2. Scalar transformations of positions.}\label{ltint:p06:g6-38}
Under a permitted scalar mixing of positions preserving prefixes, we take the functions of $\kappa$ of the flag of vector-valued prefix hulls. On a linear class both matrices of differences are applied. If the flag is the same on the whole domain, the invariant part is constant; a joint feature of position and content is checked separately.

\paragraph*{3. Block transformations of a prefix.}\label{ltint:p06:g6-39}
Under block causal replacements on complete prefixes, at each boundary we intersect the linear or affine hull and the algebra of functions with the corresponding $D_0$. For complete flags and the marked diagram we take the functions of $\kappa$. Under consistency requirements, the entire flag is preserved together with the inputs and outputs.

\paragraph*{4. Channels and positions.}\label{ltint:p06:g6-40}
Under a single consistent replacement of channels and positions, we take the functions of $\kappa$ of the joint class of the diagram. In the orthogonal case a complete system of traces of words is admissible in the domain of its completeness. Replacements suitable separately for different edges may contradict each other on a common slot.

\paragraph*{5. The entire sequence.}\label{ltint:p06:g6-41}
For a general change of coordinates with transfer of the filtration, we use the functions of $\kappa$ of the class of consistencies of the entire sequence, and in the corresponding cases of the sizes and joint graded Gram matrices. The criterion for a polynomial on the full space is applicable under a fixed linear read.

\paragraph*{6. Interlayer links.}\label{ltint:p06:g6-42}
Under independent or linked replacements of layers according to the marking, we use the functions of $\kappa$ of the common diagram. For a relative space $W/U$ we select the image of $W\cap D_0$ in $W/U$. This singles out the class that has a suitable representative. For suitability of all representatives, $U\subseteq D_0$ is required.

\paragraph*{7. Normalization and shifts.}\label{ltint:p06:g6-43}
Under admissible shifts $S_0$, centering and consistencies of normalization, for linear forms we take $S_0^\perp\cap\operatorname{row}B$ and impose equalities on $K_P$. For the logits of a softmax row at a fixed mask, these are the contrasts with zero coefficient sum on the permitted places; we also check $K_P$ and, for an external observation, $K_R$ of the actual output. For the nonlinear case the functions of $\kappa$ are used.

\paragraph*{8. Nonlinear compensation.}\label{ltint:p06:g6-44}
Under consistent nonlinear replacements with compensation in the subsequent operator, we intersect the declared algebra of functions with $D_0$ or take the functions of $\kappa$ of the attained classes with a common marking. A bijection of images at the attained points does not give a global change of coordinates.

\paragraph*{9. Actual readers.}\label{ltint:p06:g6-45}
Upon consistency of the declared stage of reading, for addressing we compare the differences of the scores under a common mask. For a fixed linear read of values we take $\operatorname{row}B$ with a check of $K_P$; for the final read we apply $D_0$ to the joined map. Compensation between heads is possible. Observation of the weights, of a separate head and of the common answer gives different $K_R$.

\paragraph*{10. Tied parameters.}\label{ltint:p06:g6-46}
Under common parameters, fixed features and degeneracies, we take the functions of $\kappa$ of the joint class preserving the links. In a linear problem we restrict the coefficients to the admissible directions and apply $D_0$. A function of the fixed parameters of a single model alone is constant on $D$ and cannot distinguish variable content.

\paragraph*{11. Tangent and finite transformations.}\label{ltint:p06:g6-47}
Upon consistency of the tangent data and the finite admissible replacements, for a local read we restrict the derivative to the tangent space. On the table of permitted scalar invariants we apply $D_0$, and to the complete classifier of the diagram $\kappa$. A derivative outside the observed data does not become accessible; integrability of an infinitesimal transformation is proved separately.

\paragraph*{12. Topology and external responses.}\label{ltint:p06:g6-48}
For replacements admissible in the given topologies and regularity classes, or for consistencies of external responses, we intersect the algebra of functions on classes with $D_0$. For complete $Y=P$ on $D$ we obtain $\mathcal A(P)$. Continuous and smooth descent have different conditions; coincidence on a finite $D$ does not prove regularity outside it.

\begin{lemma}[Algebraic selection formulas]
\label{ltint:p06:g6-49}
For each of the classifiers considered, accessibility is checked on $K_R$, and invariance additionally on $K_P$. On the full space of values, a linear form $\lambda$ is accessible through $B$ if and only if $\lambda\in\operatorname{row}B$. For a symmetric matrix $M$, the quadratic function
\[
 f(v)=v^{\mathsf T}Mv+b^{\mathsf T}v+c
\]
is constant on the fibers of $B$ if and only if
\[
 \ker B\subseteq\ker M,\qquad b\in\operatorname{row}B.
\]
In the relative space $W/U$ (for $U\subseteq W$) the classes with a suitable representative form
\[
 ((W\cap D_0)+U)/U,\qquad
 \dim=\dim(W\cap D_0)-\dim(U\cap D_0).
\]
\end{lemma}
\begin{proof}
For linear forms, constancy on the fibers is equivalent to vanishing on $\ker B$. For $h\in\ker B$ the difference of the quadratic functions equals $2v^{\mathsf T}Mh+h^{\mathsf T}Mh+b^{\mathsf T}h$. Its vanishing for all $v$ is equivalent to $Mh=0$ and $b^{\mathsf T}h=0$. For the relative space we apply the rank theorem to the kernel of the map $W\cap D_0\to W/U$ with kernel $U\cap D_0$. In the seventh family, a shift by $s\in S_0$ changes the linear form by $\lambda^{\mathsf T}s$, which gives an additional intersection.
\end{proof}
In a bounded domain of attained points, the unconditional criterion is the pairwise equalities on $K_R$ and $K_P$, and not conditions on the full space. For sufficiency we preserve the joint features before selecting the invariant parts, apply the cover of pairs and then check the actual operations. The absence of nonconstant invariant features in a separate family does not exclude its participation in a mixed carrier. All twelve specializations preserve the operator hypotheses of Theorem~\ref{p03b:b2-5} and of Appendix~\ref{p03b:operator-matrix}.

\subsection{Measures of the cache and their identification}

The measure representation of a positive normalized aggregation is established by Proposition~\ref{ltint:p00:measure}. In this subsection we additionally study the identification of precisely the marked cache from the observations available to a reader.
\begin{definition}[Measure representation of an already computed cache]
\label{ltint:p06:g6-50}
In the standard profile the keys contain a prescribed positional transformation; one and the same prefix mask and scale are included in the inner product. A varying bias requires an extension of the argument. For $n>0$ entries we define
\begin{align*}
 \mu&=\sum_{i=1}^n\delta_{k_i},&
 \nu&=\sum_{i=1}^n v_i\delta_{k_i},\\
 D(q)&=\int e^{\langle q,k\rangle}\,d\mu(k),&
 N(q)&=\int e^{\langle q,k\rangle}\,d\nu(k).
\end{align*}
Here $k_i$ are the keys, $v_i$ the values, $\mu$ is the scalar measure of multiplicities, and $\nu$ is the vector measure of sums of values. Repeated keys are counted with multiplicity. For suffix terms $D_s,N_s$ the answer equals $(N+N_s)/(D+D_s)$.
\end{definition}
The measure-theoretic view of attention and of normalized aggregates is known~\cite{p06-vuckovic2020,p06-zandieh2023}; here what is required is the joint preservation of two measures for adding already computed suffix entries. When the measures of all layers and groups are equal and the remaining live inputs are unchanged, the responses of the suffix are equal: the proof is by induction over the actual graph. Addition of measures corresponds to joining already computed arrays, and not to a statement about independent computation of prefixes.

\begin{proposition}[Identification of the measures from the numerator and the denominator]
\label{ltint:p06:measure-identification}
If both functions $D,N$ of two finite caches coincide on an open set of queries, then both measures coincide.

For two caches of the same length $n>0$, equality of the tensor moments of the measure $\mu$ of orders $0,\ldots,n$ and of the measure $\nu$ of orders $0,\ldots,n-1$ is sufficient. The order $n$ for identification of $\mu$ from its moments is sharp in the general case. If the common support is known and consists of $r$ distinct keys, then for the vector measure $\nu$ the order $r-1$ is sufficient. This bound is also sharp in the general case for arbitrary values.
\end{proposition}
\begin{proof}
We take an interior point of the open set and a direction along which the projections of all the distinct keys of the two caches are pairwise distinct. It exists outside a finite union of proper hyperplanes. For $r$ distinct keys, the derivatives along the line of orders $0,\ldots,r-1$ give a Vandermonde system with nonzero exponential factors. Nondegeneracy of the system gives equality of the coefficients of the difference of measures coordinatewise.

For the statement on moments we choose the same separating direction $u$. Denote $x_i=\langle u,k_i\rangle$. The contraction of the tensor moments of $\mu$ with powers of $u$ gives the power sums
\[
 p_j=\sum_{i=1}^n x_i^j,\qquad j=1,\ldots,n.
\]
By the Newton identities for the elementary symmetric polynomials $e_j$ we have
\[
 e_0=1,\qquad j e_j=\sum_{\ell=1}^j(-1)^{\ell-1}e_{j-\ell}p_\ell .
\]
Consequently, the sums determine all the coefficients of the monic polynomial
\[
 \prod_{i=1}^n(t-x_i)=t^n-e_1t^{n-1}+\cdots+(-1)^n e_n .
\]
Its roots with multiplicities determine the multiset of projections. Since the projection is injective on the union of the supports, equality of moments implies $\mu=\mu'$.

Now both vector measures are concentrated on one set of $r\le n$ distinct keys. The contractions of the moments of $\nu$ and $\nu'$ of orders $0,\ldots,r-1$ give a Vandermonde system for the differences of the sums of values at these keys. Hence $\nu=\nu'$.

To verify the sharpness of the second bound, we take known pairwise distinct one-dimensional keys $x_1,\ldots,x_r$. For $r\geq2$ the matrix of moments of orders $0,\ldots,r-2$ has a nonzero kernel vector $a\in\mathbb R^r$. We change the scalar sums of values at these keys by $a_i$. All the indicated moments are preserved, but the vector measure changes. For multidimensional values it suffices to change one coordinate. For $r=1$ the zero moment is necessary: without it the sum of values at the single key is unknown. Thus, without additional constraints on the values, a lower order does not ensure identification even for a known support.

For the sharpness of the first threshold, one-dimensional keys suffice. The monic polynomial $\prod_{i=1}^n(t-i)$ and the polynomial obtained from it by adding a sufficiently small nonzero real constant each have $n$ simple real roots: in disjoint neighborhoods of the original roots, opposite signs are preserved at the endpoints. Their coefficients, except for the constant term, coincide. By the same identities the power sums coincide up to order $n-1$, and the zero moment equals $n$. The multisets of roots are different, so the measures are different. The proof uses unit masses of entries with multiplicities and does not transfer this threshold to arbitrary weights.
\end{proof}
A single normalized answer usually does not identify the measures. If the values at all positions are the same and there are no suffix terms, the normalized answer does not depend on the keys. The converse statement refers to the pair $D,N$.

\subsection{Conditional quantitative estimate}
\begin{proposition}[Differences of normalized reads through moments]
\label{ltint:p06:g6-51}
Let the norms of queries, keys and prefix values be bounded by $Q_0,K_0,V$, respectively. For two caches of the same length $n$, denote by $M_j,V_j$ the means of $k^{\otimes j}$ and $k^{\otimes j}\otimes v$, and by a prime the means of the second cache. Put
\[
 a_0=Q_0K_0,\qquad r_m=e^{a_0}a_0^{m+1}/(m+1)!.
\]
Then the differences of $D/n$ and $N/n$, in modulus and in norm, do not exceed, respectively,
\begin{align*}
 U_m&=\sum_{j=0}^m\frac{Q_0^j}{j!}\|M_j-M'_j\|+2r_m,\\
 W_m&=\sum_{j=0}^m\frac{Q_0^j}{j!}\|V_j-V'_j\|+2Vr_m.
\end{align*}
For unchanged suffix arguments, the difference of the normalized answers is bounded by
\[
 e^{a_0}(W_m+V_{\rm all}U_m),
\]
where $V_{\rm all}$ is the maximum of the norms of all the values read.
\end{proposition}
\begin{proof}
We expand each exponential to order $m$. For $|\langle q,k\rangle|\le a_0$ the remainder is bounded by $r_m$. Contraction with $q^{\otimes j}$ and averaging give $U_m,W_m$; the two remainders give the corresponding coefficient 2. Multiplying the difference of the outputs by $D+D_s$ gives $N-N'$ minus the second output multiplied by $D-D'$. Since $D\ge ne^{-a_0}$, and the second output is bounded by $V_{\rm all}$ as a normalized positive sum, we obtain the stated estimate.
\end{proof}

\begin{proposition}[Transfer of the estimate to the contrast]
\label{ltint:p06:g6-52}
For a successive replacement of caches by layers, assume that the inputs of the given layer are identical in the current pair of intermediate computations, that the uniform estimates of the preceding proposition hold for all suffix queries, and that Lipschitz estimates of the rest of the graph hold on all such mixed states. Denote by $C_c(z,z')$ the sum of the corresponding local estimates multiplied by the norms of the output blocks and the subsequent Lipschitz constants in the norm of the context $c$.

Let $\lambda_s$ be the conditional law of the removed cache given $S=s$ in a context-independent experiment. We define $d_c(s,t)$ as the infimum of the mean of $C_c$ over couplings of $\lambda_s,\lambda_t$. For the contrast projection onto $H\subseteq L^2_0(S)$ and the contraction over the context we have
\[
 \|QY^-\|^2\le\frac12\mathbb E[d_c(s,t)^2]=\mathcal B^2,
\]
where $s,t$ are independent with one distribution. If $\|QT_*\|=a_*$, $\|Y-T_*\|\le E_0$ and the natural contrast is nonzero, then
\[
 j_H-\varepsilon_{\rm tr}\ge a_*-E_0-\mathcal B-\varepsilon_{\rm tr}.
\]
Positivity of the right side is sufficient for participation by Definition~\ref{ltint:p06:g6-08}.
\end{proposition}
\begin{proof}
We telescope the replacement of layers, using the common inputs of the current layer and the stated estimates on hybrid computations. For common keys and values the actual queries are taken into account; paths outside the caches require separate control. For each coupling the difference of the conditional means is bounded by the mean of $C_c$, hence also by the infimum over couplings. The contrast projection and the contraction are bounded by the centered second moment of the conditional means. For two independent copies this moment equals half the mean squared difference. Finally, $\|QY\|\ge a_*-E_0$ by the triangle inequality, and the contribution of the removed answer to the oriented contrast does not exceed $\|QY^-\|\le\mathcal B$. We obtain the last inequality.
\end{proof}
The smallness of $\mathcal B$ does not follow from the fact of training alone. The quantitative passage is retained here with an explicit condition on the actual mixed computations.

\subsection{Restriction on exact coincidence of laws}
\begin{proposition}[Preservation of separate roles after removal of the projection]
\label{ltint:p06:g6-53}
Let $u,v$ be independent and uniform on a cyclic group of order $k$, $s=u+v$. For fixed positions each role separately is independent of $s$. Before the first contextual mixing, the keys and values depend on the separate roles, so the removal of $P_H$ for $H\subseteq L^2_0(s)$ does not change them.

If distinct pairs give distinct multisets of tokens, the embeddings are free, and at least one coordinate of the projection of values is free, then in an RoPE profile with positive $\epsilon$ in RMSNorm, the mean of the values of the first layer separates such pairs for almost all parameters of a common connected open domain containing the choice described below.
\end{proposition}
\begin{proof}
Independence follows from the uniformity of the second role: the conditional law of the sum is uniform for any first role. Consequently the conditional means of functions of each role are constant and their projection onto $H$ is zero.

For embeddings along a single axis, normalization with positive $\epsilon$ admits distinct small scalars. The finite sums of distinct multisets differ outside a finite union of hyperplanes of these scalars. Hence the difference of each pair of means is a not identically zero real-analytic function of the parameters on the indicated domain. By Proposition 0 of Mityagin~\cite{c5-mityagin}, its zero set has measure zero; the same holds for a finite union over pairs.
\end{proof}
Independent constraints on the parameters may exclude the necessary choice. The complete measures after removal may preserve both roles and their sum, so coincidence of the conditional laws over different $s$ cannot be accepted automatically. It does not follow from this that an actual reader has recovered the roles or that the positive margin of the preceding subsection is impossible.

\subsection{Consistency of the joint coverage}\label{p06:alg-coverage-proof}
In Theorem~\ref{p06:alg-F1}, coincidence of the assignments on the intersections
means that each original element is assigned a
unique value regardless of the chosen group containing
it. The extension gives $x^*$ by hypothesis.
For each $v\in G_j$, from $A_v\subseteq B_j$ it follows that
$x^{(j)}|_{A_v}=x^*|_{A_v}$, so the donor value
equals $Z_v(x^*)$. This applies both to overlapping ports
and to the unchanged group. When all live arguments coincide,
the actual suffix and its conditional kernels coincide.
For a factor support, every factor either has the same
positive value as that of the donor containing it,
or is checked directly. The finite product is
positive; the required external joint law is checked
separately. Induction over the actual acts gives the recursive
form, provided the conditions are preserved at each attained state.

In~\eqref{p06:alg-G6} the mass on each diagonal atom
does not exceed the minimum of the two marginals; distributing this
minimum along the diagonal and joining the remainders, we attain the bound.
When additional edges are forbidden, a partial coupling
is equivalent to a flow with capacities equal to the marginal masses.
For a joint conditional law of assembly, the chain rule
recovers precisely the natural measure of the complete state,
and for independent marginals the decomposition of the logarithm
of the density ratio gives~\eqref{p06:alg-E14}.
For a conditional maximal coupling, identical atoms coincide
on the diagonal, and the residual mass equals TV; after a single
actual assembly function, TV does not increase.

In~\eqref{p06:rr-S} we insert a common reader with the same remainder
between the responses being compared, estimate the change of the remainder
through $L_i^r\delta_i$, and apply the reverse separation
or the upper sensitivity. For an admissible smooth
segment with a differential close to a fixed map,
integration and the reverse triangle inequality give
$\gamma_i=\sigma-\epsilon$. For the old physical defect,
the square of the sum of bounds is at most twice the sum of squares;
the normalization $d^2/(1+d^2)\leq d^2$ and summation over the
fixed catalog give the stated estimate.
The natural probabilistic signatures are bounded by Pinsker's inequality,
and mandatory failures are absent only under a separate
check. An approximate functional coverage should not
be regarded as an exact coincidence of physical states.

\subsection{Realization of joint substitutions by a causal block}
\label{p06:joint-realization-proof}

\begin{proof}[Proof of Theorem~\ref{ltint:p06:g6-31}]
We take an alphabet of the symbols $e_{j,+},e_{j,-}$ and the reading symbol $\#$; the natural prefixes have the form
\[
 e_{1,t_1}\cdots e_{m,t_m}\#.
\]
The external typed problem specifies $s(t)$ before the choice of parameters. The embedding of $e_{j,\pm}$ equals $\pm1$ on the coordinate $j$ and zero on the others, and the embedding of $\#$ and the positional shifts are zero. For zero queries and keys and the full causal mask, each head at $\#$ has weights $1/(m+1)$. For the two heads of the pair $j$, the projection of values takes the coordinate $j$ and multiplies it by $m+1$. Consequently each head returns $t_j$. The output map is the identity, and the residual input at $\#$ is zero. We mark the $2m$ physical outputs of the heads before the merging for the local FFN. They have different addresses; the natural coincidence is due to the parameters. This is a complete live boundary (Definition~\ref{ltint:p00:boundary}) for the chosen observation, and the other inputs are constant. The consistent interventions of Subsection~\ref{p03b:b6} at the outputs of the separate heads are admissible independently. An intervention before the branching would be a different experiment.

For each vertex $v\in\{-1,1\}^{2m}$ we define a hidden node
\[
 h_v(z)=\operatorname{ReLU}(\langle v,z\rangle-(2m-1)).
\]
On the sign table $h_v(v)=1$, and for $z\ne v$ the inner product does not exceed $2m-2$, so $h_v(z)=0$. Into the first output coordinate of the FFN we feed
\[
 \sum_{v\in\{-1,1\}^{2m}}(F(v)-v_1)h_v(z),
\]
and into the others, zeros. The residual addition restores $F(z)$ in the first coordinate. The output map reads it into one logit, and the remaining logits are zero. For two chosen output tokens the difference of logits equals $F(z)$; for positive probabilities the logarithm of their ratio equals the same. If the observation is an entire law, the softmax of a vector with this sign and zeros elsewhere is specified independently. Thus a single model for the given $\mathcal K$ realizes all the natural and mixed rows.
\end{proof}

\section{Proofs for the Chapter on the Homomorphism}
\label{p07:appendix}

This appendix presents in detail the action on the joint mass, the descent of an actual relation and the composition of a history, the construction of a single learnable witness, the estimates along gradient training, and the example that bounds inference from the saving in execution. The general results of the preceding chapters are used without repeated proof.

\subsection{Joint Mass and Preservation of Roles}
\label{p07:joint-proof}

Consider Proposition~\ref{ltint:p07:g2-02}. Let $x\in X_i$ contain all necessary roles, including the shared arguments of several subsequent constructors. For a given $G_i$, each row corresponds to exactly one output $y=G_i(x)$. Therefore
\[
 \sum_y B_i(y,x)=1.
\]
Summation of~\eqref{p07:mass-step} over $y$ preserves the total mass. For two successive operations, for $x\in X_1$ and $z\in X_3$,
\begin{align*}
 (B_2B_1)(z,x)
 &=\sum_{y\in X_2}B_2(z,y)B_1(y,x)\\
 &=\mathbf{1}_{\{z=G_2(G_1(x))\}}.
\end{align*}
Induction gives the formula for an arbitrary finite number of steps. In the stochastic case we replace the indicators by the declared nonnegative kernels with unit column sums; the same interchange of sums gives the composition of kernels. If a conditional observation is used, its likelihood and normalization on a positive mass are applied. Reuse of an observation does not mean repeated multiplication by a likelihood already accounted for.

For a preserved role, denote by $r_i:X_i\to R$ and $r_{i+1}:X_{i+1}\to R$ its coordinates. If $r_{i+1}\circ G_i=r_i$, then for their images
\[
 (r_{i+1})_\#((G_i)_\#m_i)=(r_i)_\#m_i.
\]
Here $g_\#$ denotes the image of a measure under the map $g$. This is a special case of composition; equality of marginals does not replace the joint law.

For example, the two binary joint masses
\[
 m_+=\frac{\delta_{00}+\delta_{11}}{2},
 \qquad
 m_-=\frac{\delta_{01}+\delta_{10}}{2}
\]
have the same individual marginals. Here $\delta_{ab}$ is the unit mass at the pair $(a,b)$. But the indicator of the difference of the two arguments sends $m_+$ to $\delta_0$ and $m_-$ to $\delta_1$. Similarly, for the operation $\operatorname{Path}$ of Theorem~\ref{p01:t13}: the middle names may coincide always or never for the same individual distributions. The mass of the undefined result differs. Therefore a shared role cannot be replaced by two independent copies of its marginal.

For a directed acyclic graph, an admissible topological order is taken and the role is preserved until its last consumer. Two orders give the same image of the mass if they realize the same external operation. This is not a statement about the admissibility of arbitrary permutations of computations.

\subsection{Descent of an Actual Relation and Closure of a History}
\label{p07:history-proof}

We make precise the formal core of Theorem~\ref{ltint:p07:g2-06}. Let $D$ be the domain of actual full inputs, $A$ the set of covered quotient tuples, and $\pi:D\to A$ a surjective projection. Let $S$ be the set of output semantic classes and $Y$ the space of actual outputs. For a defined result, the physical read $o:Y\to J$ assigns to an output a representation in the declared space $J$. Denote by $j:S\to J$ the verified representation of a class, and by $c$ the mathematical projection of the natural image onto the class. On the natural image $c(j(s))=s$; outside it such an interpretation is not required.

We distinguish three outcomes of an actual $F$: failure, successful computation of a semantically undefined value, and successful computation of a defined output. The last two outcomes are admissible results of a trial; the first is not a semantic result. In the formal core, two nested partial values are used (\texttt{Option (Option Y)}): the outer absence of a value means failure, and the inner one means semantic undefinedness.

Let the external target on $D$ depend on $\pi(x)$ and equal $f(\pi(x))$. The output trial requires that, for a defined target, the actual output have the read representation $j(f(\pi(x)))$, and for an undefined target, the computation successfully return the corresponding undefined value. Then the projection of the result onto the semantic class is single-valued. If $g$ and $g'$ agree with the actual output for all $x\in D$, then for any $a\in A$ we choose $x$ with $\pi(x)=a$. The trial gives $g(a)=g'(a)$. This proves uniqueness on the covering; an arbitrary extension to uncovered tuples is not defined. It is precisely this step that is formalized in \texttt{covered\_record\_operation}.

For the composition, denote by $x_i$ the full physical state after $i$ acts, and by $s_i$ the corresponding external joint configuration. Let $R_i(s_i,x_i)$ mean:
\begin{enumerate}
\item all live operands have correct traced representations;
\item shared roles, the full remaining arguments, and admissibility are preserved;
\item the next declared act is permitted in this reached state.
\end{enumerate}
The last condition is required only until the history is completed. The start satisfies $R_0(s_0,x_0)$. If from $R_i(s_i,x_i)$ the standard step gives a successful result $x_{i+1}$ and
\[
 R_{i+1}(G_i(s_i),x_{i+1}),
\]
then induction proves that the invariant holds at each step of a finite history. In the formalization \texttt{history\_run\_sound}, the initial condition is given by the hypothesis \texttt{h0}, the equalities $s_{i+1}=G_i(s_i)$ by the hypothesis \texttt{hsem}, and the success of the physical step and the preservation of the relation by the hypothesis \texttt{hstep}. For a marked graph, its topological order is chosen. For dependent operands, the external state includes the joint mass. The undefinedness $\bot$ is stored in the state, and a failure interrupts the execution.

The local trial and the actual transfer between locations are verified separately. In particular, the possibility of a correct answer under a change of the residual does not certify the output representation, as Lemma~\ref{ltint:p07:g2-07} shows. In the formal proof, the controlled reader is a single function of the probe and the representation; this requires an identical full residual in the physical interpretation. The proof of descent does not replace this verification.

\subsection{A Single Finite Learnable Witness}
\label{p07:witness-proof}

For the positional signal and the general realization apparatus we use Proposition~\ref{ltint:p00:bos} and Theorems~\ref{ltint:p00:f16}, \ref{ltint:p00:src:a11:thm:bridge}. The proof below additionally controls the actual reading of operands, the joint masses and the mixed histories, as well as the learning of the unknown tables.

We prove the constructive part of Theorem~\ref{ltint:p07:g2-09}. First we construct an exact arithmetic program, then we single out the unknown learnable tables, and finally we transfer the program to the normalized profile. The term length bound $M_{\rm term}$, the profile capacity $M_{\rm profile}$, and the space of all necessary working registers are fixed before the tables are chosen. In the construction of addresses below, for brevity we write $M=M_{\rm profile}$. This quantity includes the initial token and a sufficient reserve for the question, the answer, and, if necessary, the retention of the end-of-line symbol, as stated in Subsection~\ref{p07:existence}.

\subsubsection{Addresses and Actual Reading}

Let $0\leq i<M$ be a position, and let the positions $0,\ldots,i$ be allowed by the full causal mask. The unique initial token BOS has indicator $1$, and all other tokens have indicator $0$. With zero queries and keys, the similarity scores are equal to zero (including under RoPE). Taking the BOS indicator as the value, we obtain
\[
 a_i^{\mathrm{pos}}=\frac{1}{i+1}.
\]
The recovery of the absolute position from the initial token and the causal mask is proved in~\cite[Theorem~1, App.~C.1]{p07-kazemnejad2023} by the same construction: constant keys and a value equal to the indicator of the initial token. The inverse width of a selector with an initial token was computed earlier in~\cite[App.~B.1]{p07-weiss2021}; the device is also used in~\cite{p07-hayakawa2025}. The numbers $1,1/2,\ldots,1/M$ are distinct. Finite piecewise linear interpolation constructs from them the unit positional codes $e_i$; additional absolute positional embeddings are not required.

For each working register $v_j$ with bounded coordinates we single out its marked copy $V_j$. It has $M$ blocks and is equal to zero outside the block $j$, in which $v_j$ is located. A local fully connected transformation constructs such a copy using the positional selector. In particular, for $0\leq u\leq C$ and $b\in\{0,1\}$ we have
\[
 \operatorname{ReLU}(u+C(b-1))=bu.
\]
Here $b$ is the indicator of the block choice and $C$ is a common bound on the coordinate. Signed coordinates are split into positive and negative parts.

With uniform attention weights we obtain
\begin{equation}\label{p07:marked-read}
 a_i=\frac{1}{i+1}\sum_{j=0}^{i}V_j.
\end{equation}
Projection onto the block $j\leq i$ and multiplication by the known $i+1$ return $v_j$. The numerical core of this equality is formalized in \texttt{uniform\_marked\_read}. The factor and the address are chosen from a finite set of linear maps, and not by multiplying two unbounded variables. The positional code, the selectors, and the fresh registers make it possible to perform identical transformations at all positions with one architecture.

A separate syntactic segment computes, from the postfix prefix, the type, the arity, and the numbers of the completions of the operands. This is a finite function of the raw prefix, independent of the unknown semantic tables. If necessary, it is constructed by the same reading of marked tokens and finite interpolation along a separating linear form. The semantic segment receives the addresses and types, but not the raw codes of the operands, which would bypass the working representations. Each phase of completing a node changes only the allocated fresh register; the previously formed representations of the operands are accessible through~\eqref{p07:marked-read}.

As another realization of the exact reference one can use positional scores $h\log\xi_j$ with pairwise distinct positive $\xi_j$ and a finite number of heads. The output of a head has the form
\[
 z_{h,i}=\frac{\sum_{j=0}^i\xi_j^h v_j}
                  {\sum_{j=0}^i\xi_j^h}.
\]
Multiplication by the known denominator and inversion of the Vandermonde matrix on the first $i+1$ heads recover $v_0,\ldots,v_i$. For the general normalized profile below, uniform attention~\eqref{p07:marked-read} suffices; a special positional score is not required.

\subsubsection{Operations of the Whole Signature}

We fix the joint typed states of Subsection~\ref{p07:joint-proof}, with zero padding of the registers to a common finite width. Pointwise classes are encoded by unit vectors $e_s$. For a tuple of arity $k\geq1$, the indicator of selecting the row $a=(a_1,\ldots,a_k)$ is computed as
\[
 \operatorname{ReLU}\left(\sum_{\nu=1}^k
 e_{s_\nu}(a_\nu)-(k-1)\right).
\]
A nullary operation is given by the corresponding fixed column. A fully connected transformation applies the table $f^+$ to the selected row; for a formed joint mass, it reads precisely its coordinates and applies $B_i$. If the image of an already formed unnormalized mass is required, the operation remains linear. The arbitrary formation of a joint mass from independent marginals is not assumed here.

In particular, all operations of Theorem~\ref{p01:t13} are covered: attachment of a sign relation, composition of relation words, formation of a proposition, of a one-element conjunction and of a union, the converse formulation, $\operatorname{Path}$, both sides of $\operatorname{UseLaw}$, and the description of a law. When the required shared names, types, or words do not match, precisely the declared domain of definition is taken into account; on a row that is type-admissible but semantically undefined, the result is $\bot$. The true law is an explicit operand of $\operatorname{UseLaw}$, and the description of a law does not establish its truth. All other declared finite operations are covered by the common deterministic kernel, and not by a separate physical hypothesis for each operation.

Induction on the order of completions of the postfix nodes: the previously formed representations of the operands are read by actual attention, the representation of the result is formed in a new group, and the other live roles are preserved. For an admissible mixed history, the donor representation is replaced in the declared group, including the consistent physical copies; for a joint mass, the joint object is replaced. The same program works on the reached mixed state, and not only on the original natural trace. For an essential argument, two compatible substitutions that change the independent target change the actual output representation.

Consider an explicit two-act example. In a world with names $A,A',B,C,D$, with the relation
\[
 E=\{(A,B),(A',B),(B,C),(C,D)\}
\]
and an admissible relation length of at least three, take the propositions $p=(A,E,B)$, $q=(B,E,C)$, $v=(C,E,D)$ and the donor $p'=(A',E,B)$. The first act $\operatorname{Path}(p,q)$ forms
\[
 s=(A,\operatorname{rel}(EE),C).
\]
The second reads precisely the representation $s$ and the representation $v$, obtaining
\[
 t=(A,\operatorname{rel}(EEE),D).
\]
The donor trace forms $s'=(A',\operatorname{rel}(EE),C)$; when only the corresponding representation and its consistent copies are replaced, the second act obtains
\[
 t'=(A',\operatorname{rel}(EEE),D).
\]
The common end $C$ is preserved, both results are true, but $t\ne t'$, and the probes of the language of the full signature distinguish them. If the middle name does not match, the result is $\bot$. If the true law $(r,EEE)$, where $E_r=E^3$, is then presented, $\operatorname{UseLaw}$ is applied, and not merely the description of a law. Thus two successive acts and the further use of the law have been verified. For a pointwise code, the centered representation is obtained by subtracting a fixed mean; replacement of the centered representation is equivalent to replacement of the unit code.

For natural ambiguous inputs, before the tables are chosen, a finite catalog of manifestations with independent joint masses and probes is specified. For a normalized mass $m$, the probe of the coordinate $s$ may have the probability
\[
 p_s(m)=\frac14+\frac{m(s)}2.
\]
It distinguishes joint masses by the full set of coordinates. The initial recognizer of the catalog is fixed in advance. For an unnormalized mass, the scale is additionally preserved, which is not determined by a single normalized signature. This is a nonempty natural probabilistic interface; an arbitrary hidden posterior law is not derived from the NLL.

\subsubsection{Learning the Tables}

Let $H$ be the finite set of all tables of strict totalizations with the declared types; single-use terms fit within the bound $M_{\rm term}$. The value $\bot$ on a type-admissible row belongs to the set of unknown results. In each candidate the architecture, the syntactic selectors, the registers, and the initial recognizers are the same; the coefficients of the semantic tables change. By Proposition~\ref{p01:t51}, each row has a natural manifestation of positive mass and a text question about its result. The law of the input prefixes does not depend on $h\in H$. Denote by $h_*$ the table of the language.

For $h\ne h_*$, denote by $r$ a nonmatching row, and by $t_r$ its single-use term. Let $u=h_*(r)$ and $v=h(r)$, $u\ne v$. The prefixes $t_r\,?_u$ and $t_r\,?_v$ are different and have positive masses. In the first case the conditional answer laws have the parameters $3/4$ and $1/4$, and in the second $1/4$ and $3/4$. For the relative entropy in the first case,
\begin{align*}
 \operatorname{KL}(\operatorname{Ber}(3/4)\Vert
                    \operatorname{Ber}(1/4))
 &=\frac34\log 3+\frac14\log(1/3)\\
 &=\frac{\log 3}{2}.
\end{align*}
In the second case the relative entropy has the same value. If an equal mass $1-\lambda$ is distributed over the remaining tokens, their contributions are zero, and the contribution of each question is multiplied by $\lambda$. For $\lambda=1$ we obtain the original abstract law. Denote by $\mu(t\,?_s)$ the mass of a diagnostic prefix and by $\mu_{\min}$ the smallest of these positive masses over the full catalog. From the chain decomposition of the risk and the nonnegativity of the remaining summands we obtain
\[
 R(h)-R(h_*)\geq
 \frac{\lambda\log 3}{2}
 \sum_{r:\,h(r)\ne h_*(r)}
 \bigl(\mu(t_r\,?_{h_*(r)})+\mu(t_r\,?_{h(r)})\bigr).
\]
Different rows correspond to different single-use terms, so the same diagnostic prefix is not repeated in the sum. For any incorrect table
\[
 R(h)-R(h_*)\geq\mu_{\min}\lambda\log 3=\delta.
\]
Additional natural probes of joint masses give nonnegative summands for the correct table and do not remove the lower bound, provided the positive weights of the original probes are preserved.

Denote by $\ell(h;y)$ the sum of the negative logarithms of the probabilities of the predicted tokens of the text $y$. The risk and its empirical analogue are defined in the same units:
\[
 R(h)=\mathbb E\,\ell(h;Y),\qquad
 R_n(h)=\frac1n\sum_{j=1}^n\ell(h;Y_j).
\]
If instead the common mean over all tokens of the sample is used, the denominator equals the total number of predicted tokens and does not depend on $h$. The empirical minimizer does not change, while the limiting risk, its gap, and the absolute tolerances are divided by the average number of predicted tokens in a text. The mean over texts of the already normalized losses of each text is a different objective function. For independent identically distributed texts of a finite catalog, the strong law gives simultaneous convergence of the frequencies. For finite logits the positive conditional probabilities on the catalog are bounded away from zero, so the finite losses are integrable. The finiteness of $H$ gives
\[
 \max_{h\in H}|R_n(h)-R(h)|\longrightarrow0
 \quad\text{almost surely}.
\]
As soon as the maximum is less than $\delta/2$, any empirical minimizer equals $h_*$. For nonzero approximations of the risk, the corresponding positive gap is applied. This is a choice within a previously defined finite family, and not convergence of the gradient dynamics.

\subsubsection{Normalization and Smooth Fully Connected Transformations}

We now transfer the finite program to a sufficient causal profile with normalization before attention and before the fully connected transformation. We consider exact real arithmetic, a positive RMSNorm parameter $\varepsilon$, unit gains, a fixed RoPE, and an independent linear output. All reference working states lie in the declared compact domains, including the consistent mixed inputs.

Let $x\in\mathbb R^d$ be a reference state and $X=\sigma x$ the rescaled state of the actual profile, $\sigma>0$. Then
\begin{equation}\label{p07:rms-limit}
 \frac{\sqrt{\varepsilon}}{\sigma}
 \operatorname{RMSNorm}_\varepsilon(\sigma x)
 =
 \frac{x}{\sqrt{1+\sigma^2\|x\|^2/(d\varepsilon)}}.
\end{equation}
The right-hand side tends uniformly to $x$ on any fixed ball as $\sigma\to0$. The factor $\sqrt{\varepsilon}/\sigma$ is included in the input linear maps, and the output before the residual connection is multiplied by $\sigma$. Then in the rescaled coordinates the residual connection corresponds, in the limit, to the addition $x+F(x)$. Constants are realized by an admissible bias or by a preserved constant coordinate. For uniform heads $Q=K=0$, and RoPE does not change the zero scores. If there is a final RMSNorm, the same compensation is applied before the linear output.

For $k>0$ we have the uniform estimate
\[
 \left|\frac{\operatorname{SiLU}(ku)}{k}
       -\operatorname{ReLU}(u)\right|\leq\frac1k.
\]
Indeed, the modulus of the difference equals $|u|/(1+\exp(k|u|))$. For gated SiLU, a constant branch is taken, by means of a bias or a controlled constant coordinate; the deviation of the normalized coordinate is also taken into account. Therefore finite piecewise linear programs of interpolation and selection are approximated by smooth blocks on compact sets. For any fixed $\sigma>0$ and finite $k$, all the parameters used are finite.

Let $T_j$ be the next continuous reference transformation and $\widehat T_j$ its approximation in the rescaled coordinates. On a compact neighborhood of the reached states,
\[
 \sup_x\|\widehat T_j(x)-T_j(x)\|\to0.
\]
If the preceding approximate states converge uniformly, then the uniform continuity of $T_j$ on the extended compact set gives convergence after the next step. Finite induction extends to the whole program, including the linear operations of substituting marked physical representations. The admissibility of mixed inputs is preserved by a separate contract; it does not follow from the smallness of the error without a margin.

There is a finite number of phases, table candidates, and declared types, and the working domains are bounded. Therefore a single choice of a sufficient architecture, $\sigma$, and $k$ works simultaneously for all of them. For discrete messages, the minimal positive margin of the separating actual probes makes it possible to preserve the class and the distinguishable effect of the donor replacement. For a joint continuous mass, \eqref{p07:mass-error} follows from $\|B_i\|_{1\to1}=1$, if the local defect is measured on the actually reached admissible domain. Neither the exact equality of physical vectors nor the membership of an approximate representation in the exact natural image follows from this.

For the output law, finite interpolation specifies the logits from the read working message and the syntactic question. The preceding tokens, the question, and EOS enter the ordinary NLL; their common law is realized independently of the unknown table. Zero probabilities of the external law are approximated by finite negative logits. On the positive support of the finite catalog the NLL is continuous. We choose an approximation for which
\[
 \max_{h\in H}|\widehat R(h)-R(h)|<\frac{\delta}{4}.
\]
Then for $h\ne h_*$
\[
 \widehat R(h)-\widehat R(h_*)>\frac{\delta}{2}.
\]
The convergence of the empirical risks for this fixed finite family is preserved. This completes the proof of the learning of the tables and of the stability of the discrete classes in one sufficient normalized profile. Exact causal isolation of bypass branches, arbitrary LayerNorm, and accuracy in machine arithmetic remain outside the conclusion.

\subsection{Estimates Along Gradient Training}
\label{p07:asym-training-proof}

\paragraph{Proof of Theorem~\ref{ltint:p07:asym-60}.}
For $L_t>0$, condition~\eqref{p07:asym-progress} and the Cauchy inequality give
\[
 L_t\leq-\langle\nabla R_t,u\rangle
 \leq\|\nabla R_t\|\sqrt{K L_t},
 \qquad \|\nabla R_t\|^2\geq L_t/K .
\]
By Lemma~\ref{p04:o4}
\[
 L_{t+1}\leq L_t-\frac{\eta}{2}\|\nabla R_t\|^2
 \leq q L_t.
\]
If $L_t=0$ inside the domain of the lower bound of the risk, this point is locally minimal and the gradient is zero. For positive $L_t$, dividing the difference $L_t-L_{t+1}$ by the sum of the square roots gives
\begin{equation}
 \sqrt{L_t}-\sqrt{L_{t+1}}
 \geq\frac{\eta\|\nabla R_t\|^2}{4\sqrt{L_t}}
 \geq\frac{\|\theta_{t+1}-\theta_t\|}{4\sqrt K}.
 \label{p07:asym-length}
\end{equation}
By assumption, the whole next step segment from the ball lies in the domain of the estimates. Summation of~\eqref{p07:asym-length} bounds the length of the path from $l$ to $T$ by $4\sqrt K(\sqrt{L_l}-\sqrt{L_T})$. Induction keeps the iterates in the closed ball of radius $4\sqrt{K L_l}$. Therefore the estimates hold for all steps, $L_T\leq q^{T-l}L_l$, and the series of lengths is finite. In a finite-dimensional parameter space the sequence converges. The limit lies inside the admissible domain and attains the risk $R_B+d$, the lower bound of the risk in the neighborhood. It is a local minimum, i.e., a trained configuration in the sense of Definition~\ref{p04:o5}.

From the Lipschitz property of $V$ and the estimate of the path length,
\[
 \|V_T\|\leq\|V_l\|+
       4\sqrt{K/J}(\sqrt{L_l}-\sqrt{L_T}).
\]
We apply~\eqref{p07:asym-natural} and $\sqrt{d+L_T}\leq\sqrt d+\sqrt{L_T}$, which gives~\eqref{p07:asym-growth}. The continuity of the natural law and of $V$ gives the convergence of $Y$ and $\mathcal C_T$. At the start $\|Y_l\|\geq\|X_l\|-\|V_l\|$, and in the limit $\|Y_\infty\|\leq F$. Under the positive gap from the statement, both bounds can be squared; subtraction gives~\eqref{p07:asym-strict}.

Verification of~\eqref{p07:asym-progress} through logits: the convexity of the tabular risk $\mathcal R$ gives $D\mathcal R(Z)[Z^0-Z]\leq\mathcal R(Z^0)-\mathcal R(Z)=-L$. By the chain rule, the left-hand side is $DR[u]$. If $Z^0-Z$ belongs to the image of the differential, the norm of the minimal solution does not exceed $\|Z^0-Z\|/\sigma$; hence the stated estimate of $K$. The attainability of the finite table and the lower bound of the risk cannot be replaced by approximate invertibility on one arbitrary set of mixed rows.

\paragraph{Proof of Theorem~\ref{ltint:p07:asym-62}.}
By the definition of $B$ and $w$
\[
 g=A^*z=U^*Y+B^*Y+A^*w,\qquad \nabla D=2U^*Y .
\]
Denoting $v=\|U^*Y\|$, by the first condition of~\eqref{p07:asym-forms} we obtain
\[
 \langle\nabla D,g\rangle\geq 2(1-\rho)v^2-2b_t v
 \geq(1-\rho)v^2-\frac{b_t^2}{1-\rho}.
\]
The second condition with $u=Y$ gives $v^2\geq mS_t$, since $\|Y_h\|^2=\mu_h e_t(h)$. By the descent lemma for $D$ along the actual step $-\eta g$
\[
 D_{t+1}\leq D_t-\eta\langle\nabla D,g\rangle+
                  \frac{M\eta^2}{2}\|g_t\|^2 .
\]
The passage to $\mathcal C=1-D$ gives~\eqref{p07:asym-directed}--\eqref{p07:asym-remainder}. The first term of $r_t$ is summable by assumption, and the second by Lemma~\ref{p04:o4}. The condition on possible route changes requires their losses to be accounted for separately; the smooth estimate itself does not bound them.

\paragraph{Proof of Corollary~\ref{ltint:p07:asym-63}.}
The sequence $\mathcal C_t+\sum_{j<t}r_j$ is nondecreasing and bounded above by the number $1+\sum_jr_j$. Consequently, $\mathcal C_t$ converges. Summation of~\eqref{p07:asym-directed} gives the stated bound on $\sum_t S_t$. If $\liminf_tG_t(h)>0$, then for $\mu_h>0$ the series $\sum_t e_t(h)$ is finite on the tail, hence $e_t(h)\to0$. The total contribution of such histories to the complement to one of the limiting defect is at least their mass $p$, since the contributions of the others are nonnegative. A strict decrease of the defect follows from the same total estimate under the stated condition.

Under the uniform lower bound $G_t(h)\geq g_0$ we have $S_t\geq g_0 D_t$. After decreasing $a$ we obtain $D_{t+1}\leq(1-ag_0)D_t+r_t$. Iteration gives~\eqref{p07:asym-geometric}. For $\beta=1-ag_0\in[0,1)$ the initial part tends to zero. In the convolution $\sum_{j<t}\beta^{t-1-j}r_j$ the finite initial sum tends to zero, and the tail does not exceed the tail of $\sum_j r_j$. Therefore the whole convolution tends to zero. For $\beta=0$ only the last term remains, with the usual convention $\beta^0=1$.

\subsection{An Example of Different Transfer under the Same Trained Law}
\label{p07:asym-obstruction-proof}

We give the details of Proposition~\ref{ltint:p07:asym-64}. The construction refers to one finite profile with ordinary standard operations. It verifies the boundary of the universal conclusion, and not the frequency of mechanisms in an arbitrary profile.

\paragraph{The language and the natural local minimum.}
Let the auxiliary start $g$ be followed by three equiprobable symbols $a,b,c\in\{-1,1\}$, and then by one of $k\geq2$ questions $j$. The lower value $s=abc$ is needed before the question, and the upper result is $r_js$, where $r_j\in\{-1,1\}$. The questions have equal probabilities for any triple. Separate pairs of answer symbols may be chosen for the lower operation and for each question. All eight triples have positive equal masses on the compared uses.

Let the vocabulary contain $m$ ordinary symbols and EOS, let $V_{\mathrm{ord}}=\{v\in\mathbb R^m:\sum_i v_i=0\}$, and let
\[
 Q(t,b_0)=\operatorname{softmax}(t_1,\ldots,t_m,b_0),
 \qquad t\in V_{\mathrm{ord}}.
\]
Denote by $h$ the difference of the two unit coordinates of the answer symbols in $V_{\mathrm{ord}}$. We choose $t^*$ so that $Q(t^*,b_0)$ has probabilities $1/3$ on each of these symbols. On the marked rows we specify the natural law
\begin{align}
 p_{gabc}&=Q(t^*+\lambda s h,b_0),\notag\\
 p_{gabcj}&=Q(t^*+\lambda r_j s h,b_0),\qquad \lambda>0 .
 \label{p07:asym-ob-law}
\end{align}
Different questions may use different $t^*,h$. A change of sign interchanges the two answers and does not change the probabilities of the questions. The difference of the conditional laws of opposite values in total variation equals
\[
 \gamma=\frac{2\sinh\lambda}{1+2\cosh\lambda}>0.
\]
The required positive rows are compatible with one $b_0$: the equality
\[
 p_{\mathrm{EOS}}=e^{b_0}\left(\prod_{i=1}^m p_i\right)^{1/m}
\]
for a free pair of ordinary probabilities with a given residual sum $s_0$ determines their product. For a sufficiently large common $b_0$ it lies between zero and $s_0^2/4$; two positive roots give the required row. We take a sufficiently large finite vocabulary, in particular two free symbols and auxiliary branches with positive masses.

Since EOS is mandatory at the last level of the finite language, exact learning of all conditional laws by a finite softmax is not required and is not assumed. We show the attainability of one and the same local minimum of the whole natural loss. On the other internal rows we specify $Q(t_x,b_0)$, where most of the unspecified rows have $t_x=0$. On separate auxiliary branches we choose $m$ reference rows with affinely independent $t_x$ in $V_{\mathrm{ord}}$ (zero and a basis). Let $e=Q(0,b_0)_{\mathrm{EOS}}$ and $n=(-1/m,\ldots,-1/m,1)$. At the last level $|x|=N-1$ we set the reference logits $t_x=0$, and on a separate auxiliary row $z_0$ with positive mass and $t_{z_0}=0$ we specify the law $Q(0,b_0)-\alpha n$, where
\[
 P(z_0)\alpha=(1-e)M_N,\qquad
 M_N=\sum_{|x|=N-1}P(x).
\]
For fixed finite special rows, the mass $M_N(\alpha)$ is continuous in $\alpha\in[0,e/2]$ and tends uniformly to zero with $N$, since further on the continuation probability $1-e<1$ acts. For sufficiently large $N$, the stated equality has a positive solution on this interval by the intermediate value theorem. All internal rows are positive, and the finite law is normalized by the chain rule. It is fixed before the choice of starts.

In a profile of width $d=m-1$ with an independent affine output head and an invertible ordinary centered part of this head, the coordinates of the natural table have the local form
\[
 q_x=Q(t'_x,\beta+\langle w,t'_x\rangle),
 \qquad t'_x,w\in V_{\mathrm{ord}} .
\]
Indeed, after subtracting the mean of the ordinary logits, the last logit is an affine function of the first ones. At the reference point $t'_x=t_x$, $\beta=b_0$, $w=0$ (on the marked rows $t_x$ is specified by~\eqref{p07:asym-ob-law}). The errors $q_x-p_x$ are zero on all internal rows except $z_0$, and on $z_0$ and at the last level they equal $\alpha n$ and $-(1-e)n$, respectively. They are orthogonal to the ordinary centered logits; on these rows $t_x=0$. The derivative with respect to $\beta$ vanishes by the compensation equality. Consequently, the tabular expected risk has zero gradient.

For the variations denote $U^2=\sum_x P(x)\|\delta t_x\|^2$, $B^2=|\delta\beta|^2+\|\delta w\|^2$. The Hessian of the cross-entropy in the logits is the variance of their increments. In the coordinates $V_{\mathrm{ord}}\times\mathbb R$ it is positive definite on each reference row. On the finite set of reference values used there is a common lower bound $\mu>0$, and the affine independence of the auxiliary rows gives
$\sum_xP(x)|\delta\beta+\langle\delta w,t_x\rangle|^2\geq c_0B^2$, $c_0>0$. The only term of the second derivative that arises from the bilinearity of the last logit is bounded in modulus by $2UB\sqrt{P(z_0)\alpha^2+M_N(1-e)^2}$. Therefore
\[
 D^2R_{\mathrm{tab}}\geq
 \mu(U^2+c_0B^2)-2UB\sqrt{P(z_0)\alpha^2+M_N(1-e)^2}.
\]
For sufficiently large finite $N$ this form is positive definite. A strict local minimum is obtained in the independent coordinates of the natural table, with exact marked predictions. A global minimum is not required here. The errors of the mandatory EOS and of the compensating row are kept the same in both mechanisms.

\paragraph{Realization of the two ways in one profile.}
We use the last two blocks of a smooth pre-norm decoder with a positive RMSNorm offset, ordinary attention with RoPE, residual connections, an FFN with SiLU, and an independent output head. We choose the width $d\geq6$ compatible with the positional rotation, enlarging the vocabulary if necessary. Before these blocks, the output residual branches at the reference point may be zero; all independent parameters remain free during training.

We justify the possibility of a finite assignment of states. With constant query and key before rotation, the score at distance $j$ has the form $h_0\cos j$ on a rotated pair of frequency one. For different lengths, the BOS coefficients differ at $h_0=0$; for different rows of the same length with the same denominator, the numerator of the coefficient of at least one sign differs as an analytic function of $h_0$. Indeed, the difference is a nontrivial linear combination of exponentials with distinct exponents $\cos j$ for integer distances. Their independence follows from the Vandermonde matrix after differentiation. We choose $h_0$ outside the union of a finite number of equality conditions, and then the scalar values of the symbols outside a finite number of hyperplanes. Attention separates all required finite prefixes. The residual connection and the RMSNorm with a positive offset, smooth and invertible on its image, preserve distinguishability under a suitable choice of coordinates.

For pairwise different inputs of the FFN we choose a separating linear form with ordered values $\xi_1<\dots<\xi_n$. In each gap $\xi_i<l_i<r_i<\xi_{i+1}$ we take the features
\[
 H_i(t)=
 \frac{\operatorname{SiLU}(k_0(t-l_i))-
       \operatorname{SiLU}(k_0(t-r_i))}{k_0(r_i-l_i)}.
\]
Together with the constant, the matrix of values at the nodes tends, as $k_0\to\infty$, to a nondegenerate step matrix. For finite sufficiently large $k_0$ the output matrix of the FFN assigns any required increments at these nodes and has full rank on the table. The increments can be assigned before the final normalization: its image contains the required rescaled preimages of the logits for a sufficient scale of the independent output head.

In the penultimate block we thus assign at each prefix $x$ a residual state $z_x$ whose normalized image at the input of the last block equals
\[
 (\nu_{\mathrm{last}(x)},\,\zeta s_x,\,d_x,\,0,\,0,\ldots),
 \qquad
 s_x=\begin{cases}
 abc,&x=gabc,\\
 0,&\text{otherwise},
 \end{cases}
 \qquad \zeta>0 .
\]
The first coordinate encodes the last symbol. The scales are chosen inside the ball of invertibility of the normalization. The third coordinates of the $z_x$ themselves are pairwise different; this can be achieved by choosing $d_x$, excluding a finite number of values. The last head does not read the third coordinate, but it is preserved in the residual connection of the current position. Constant queries and keys with positional rotation give positive weights. In the last cache, the first and, with a factor $\tau\in[0,1]$, the second coordinate of the value are written. Their weighted sums go into the fourth and fifth coordinates of the residual. The old third coordinates are not transmitted through the keys or values. For $\tau=0$ all variable parts of the live memory depend only on individual symbols and positions, although $s$ has already been computed in the previous residual. For $\tau=1$, a change of the sign representation of the previous position to the donor value changes the fifth coordinate of the next state at the same recipient. All natural inputs of the last FFN are separated by the third coordinate; the variants of donor substitution at one recipient are separated by the fifth coordinate.

At both points the last FFN assigns the same natural table. For $\tau=1$ the law~\eqref{p07:asym-ob-law} with the donor value $s'$ is assigned at the additional donor nodes. This is an assignment of reference weights, and not the addition of mixed trials to the expected risk. We take the width of both points sufficient for the extended catalog.

One can choose a single finite set of hidden features that has full rank on the natural nodes for all $\tau\in[0,1]$: local full-rank sets give an open cover of the compact interval, and we take the union of a finite subcover and the additional features of the mixed nodes at $\tau=1$. Let $H(\tau)$ be their matrix with the columns of natural features (with a constant), and $B(\tau)$ the required natural increments of the residual. If $V_1$ realizes the natural and mixed assignments at $\tau=1$, then
\[
 V(\tau)=V_1+
 (B(\tau)-V_1 H(\tau))(H(\tau)^{\mathsf T}H(\tau))^{-1}
                  H(\tau)^{\mathsf T}
\]
gives $V(\tau)H(\tau)=B(\tau)$ and $V(1)=V_1$. The profile is the same, all natural predictions are unchanged, and all points of the path are locally minimal with respect to the expected risk. The formula describes an available exchange, but not a training algorithm.

\paragraph{Attainment of the local minima by ordinary descent.}
The map $\mathcal G$ from all free parameters to the independent coordinates of the natural table has full row rank at both reference points: the ordinary rows change through the last FFN, and $\beta,w$ through the independent EOS row and its bias. Full rank is preserved in a neighborhood. The positive Hessian of the tabular risk and the lower singular bound $\sigma>0$ for $D\mathcal G^*$ give
\[
 \|\nabla R\|^2\geq 2\mu_0\sigma^2 (R-R_*),
\]
where $\mu_0>0$ is the lower bound of the tabular Hessian in a neighborhood of the minimum $R_*$. As in Theorem~\ref{c4:t37}, for a common sufficiently small constant step we choose open sets of starts with a small positive loss and a sufficient margin up to the boundary of the neighborhood. The estimate of the path length from~\eqref{p07:asym-length}, applied with the local level $R_*$ and the stated lower bound of the gradient, keeps all iterates in the neighborhood. The limit exists and has the same tabular natural loss and the same natural table. All parameters are trained simultaneously. For $\tau=0$, a change of the previous sign representation at the center does not change the upper answer; in a small neighborhood the influence is arbitrarily small by continuity. For $\tau=1$, the corresponding substitution at the center gives the donor answer. The strict gap $\gamma$ preserves the difference of the mechanisms in sufficiently small neighborhoods. Thus the difference is attained not only at the two separately assigned points.

\paragraph{Strict comparison of the costs.}
Take the full cache before the question as one group. Denote by $J_s$ the conditional semantic component of the sign representation, and by $R_x$ the centered residual, as in the resource contract of Chapter~\ref{c5:chapter}. We vary these arguments independently over the finite natural values with an added zero, keeping the common question. The cost equals
\[
 L_J\|J\|_2+L_R\|R\|_2,
\]
where the Lipschitz constants are the smallest ones for the stated product, and the norms of the arguments are root-mean-square over the triples. The vector of answers over the questions on the natural domain has the form $p_0+s v$, $a_0=\|v\|>0$.

Let $Y^-$ be the response at $J=0$. By the definition of $J$, both conditional means $R_+,R_-$ at $s=\pm1$ are zero. For independent residuals of these two conditional laws,
\begin{equation}
 2\|\mathbb E[sY^-]\|
 \leq L_R\sqrt{\mathbb E\|R_+-R_-\|^2}
 =\sqrt2 L_R\|R\|_2 .
 \label{p07:asym-ob-price}
\end{equation}
Under a full bypass, the answer is preserved after zeroing, and its cost is at least $\sqrt2 a_0$. At the endpoint with $\tau=0$, the conditional means of the full live memory coincide, since each individual symbol has the same marginal at $s=\pm1$; consequently $J=0$. The lower bound applies also to any competitor of the full bypass with the same natural answers under the given contract.

At the endpoint with transfer, the only component of the conditional mean of the cache that changes with $s$ equals $us$, $u\ne0$. For each natural residual and for the zero residual, we assign the answers $p_0+jv$ for the representation $ju$, $j=\pm1$, and for $j=0$ we take $p^*=Q(t^*,b_0)$. The last choice, unlike an arbitrary mean probabilistic row, lies in the image of the same affine head. The assignments are realizable by the same finite interpolation: for a natural residual the three values of the channel are separated by the fifth coordinate; for the zero residual, averaged single-symbol values are used at the former places. They are separated from the natural prefixes by the difference of the formal positional coefficients (half coefficients instead of unit ones); the same argument of independence of exponentials holds for rational coefficients. A sufficient width is chosen before training, and the third coordinates at the additional inputs can be separated from the others. The last attention distinguishes the three values of $j$. Thus there are no additional assignment conflicts.

Then $L_R=0$ and $L_J\|u\|\leq a_0+\|p^*-p_0\|$. For $\lambda=\log(6/5)$ the probabilities of the two answers and the total mass of the remaining symbols after the shift equal $(36,25,30)/91$, with the first two interchanged when the sign changes; the proportions of the remaining symbols are preserved. Hence
\[
 a_0=\frac{11\sqrt2}{182},\qquad
 \|p^*-p_0\|\leq\frac{\sqrt6}{546},\qquad
 \frac{\|p^*-p_0\|}{a_0}\leq\frac{\sqrt3}{33}<0.1 .
\]
The same estimates hold in the norm over questions. The cost of the available reading is less than $1.1a_0$, and the cost of the full bypass is at least $\sqrt2 a_0$. The sizes of the matrices, the number of positions, and of dense operations do not change.

To apply this to the tail of the trajectory, and not only to the two centers, in a sufficiently small neighborhood of the bypass endpoint the natural answers and the response to removal are close to the reference ones. By~\eqref{p07:asym-ob-price}, the cost of the actual nearly full bypass and the lower bound of the cost of the full bypass remain above $1.3a_0$ after shrinking the neighborhood. An economical competitor with the current natural table is obtained by taking the parameters of the last block from the economical point (including the included projection of value transfer) and adjusting the output matrix of the last FFN by a right inverse for the natural columns. The head is tuned to the current common $\beta,w$ and the ordinary logits. If necessary, we preserve the early weights of the current network itself, which are close to the common early weights of the two reference points. Full rank is an open condition, and the values of the natural residuals at the economical point are pairwise different and nonzero, and the representations $-u,0,u$ are different. Therefore the ratios of differences on the finite product are continuous in a small neighborhood, and the cost of the competitor remains below $1.2a_0$. The class of the full bypass with the current table is nonempty: we apply the right inverse at the reference endpoint with transfer switched off, without changing the single-symbol keys and values. We fix the tolerance of the reader with respect to the donor law to be less than a quarter of the gap $\gamma$. Thus comparability is preserved, and the difference of costs on the stated requirement is bounded below by a positive constant.

At the same time, the donor replacement of the previous representation in a small neighborhood of the bypass endpoint is close to the zero intervention; the target laws of opposite values have the gap $\gamma$. At least one trial of fixed positive weight has an error bounded away from zero on the whole tail. For the history containing the given operation and its questions, we obtain $\liminf_t S_t>0$. This is incompatible with the conclusion of Corollary~\ref{ltint:p07:asym-63} for any $a>0$ and summable $r_t$. This proves the boundary of Proposition~\ref{ltint:p07:asym-64}.

\subsection{The Functional Factor and Actual Compositions}\label{p07:alg-factor-proof}
In Theorem~\ref{p07:alg-A10}, two different external classes
cannot be the label of one physical state:
its sufficient observation under the same contract
cannot equal two different signatures.
Two states of one label have identical basic
observations. For deterministic actions on saturated
domains, induction over the declared finite context
preserves the coincidence of definiteness, target label,
and observations. Conversely, the basic sufficient signature
distinguishes the classes. For the relation of alternative executions
under the same conditions, the set of classes of normal results
is one and the same singleton on
a defined class and empty on a correctly undefined one.
By Theorem~\ref{p03b:alg-rel-desc}, this descends
to a partial action with an actual lift of compositions.
Thus $\varphi_i$ is bijective on the covering;
the label of the result is $f(\pi_i(z))$, which gives
\eqref{p07:alg-A11}. Under full coverage, the equality
of the external partial actions is equivalent to the equality of the
induced ones, including their domains, by the bijectivity
of $\varphi_i$. A random realization requires a commuting
conditional kernel, and not an arbitrary choice of a representative.
Causal conditions are necessary for attributing the result
to the use of a previously formed operand.

\subsection{Bounds on the Functional Defect}\label{p07:alg-bound-proof}

For the comparison of full continuation laws, the general stepwise contract of Proposition~\ref{ltint:p00:f15} is applied; the targeted estimate given below uses the weights of the target prefixes and is not replaced by a uniform bound.
For each comparable row,
$\|q_h-p_h\|\leq\|q_n-p_n\|+r_h+s_h$.
The triangle inequality in $L^2$ with the given weights and
$\sum_h\omega_h\|q_n-p_n\|^2\leq2cL_N$ by Pinsker's inequality
prove~\eqref{p07:alg-J2-eq}.
The Jacobian of the softmax is the covariance of a categorical
indicator and has norm at most one,
so integration along a segment of logits gives
the stated pairwise bound. This does not require the existence of
a physical intermediate input on the segment of activations.
For a naturally covered group we apply
Proposition~\ref{p06:alg-E13}; for a contrast group, the
proved estimates of Chapter~\ref{c4:chapter}; for a price group,
\eqref{c5:alg-I11-eq} and the triangle inequality.
Summation over disjoint groups gives
\eqref{p07:alg-I18}. Additional nonzero residuals
are included before the corresponding bound is squared.
For the direct mosaic estimate, the spectral
form of pairs on the residual space gives
$\sum_h\mu_h\|R^h-R(y(h))\|^2\leq\kappa_R\|R\|_\mu^2$.
Minkowski's inequality gives~\eqref{p07:alg-I20}; the joint price
contract with the corresponding constants gives
\eqref{p07:alg-I21}. No intermediate neutral
operation, other than those required by the price contract itself,
is introduced for the direct mosaic bound.

In Theorem~\ref{p07:alg-J6} all losses are nonnegative,
and each normalized loss is at most one.
The verification of a sufficient block gives
$w_Bd_B^2\leq D_F\leq\mathcal E$.
Under~\eqref{p07:alg-J6-eq}, the distance to the true
signature is strictly less than half the minimal gap;
by the triangle inequality, the distance to any other signature
is strictly greater than half the gap. The full contribution
of any mandatory unknown or failed
row (by the status check or by its own accounted weight)
would exceed the threshold, so there are no such rows.
On the declared comparable pairs with the corresponding
gap, the sum of errors is less than the gap; we apply
Proposition~\ref{p06:alg-A8} given the proved origin
and admissibility. For each generator, the set of
classes of actual normal results is now
a singleton (or empty on a correctly undefined
row). Given independently verified availability
from each representative, the descent and the lift
of Theorem~\ref{p03b:alg-rel-desc} apply.
The composition is preserved on the actually reached
intermediate states. The exactness of the discrete
gauge does not mean equality of probabilities;
without a gap the triangle inequality gives only an approximation.

\subsection{Directedness of the Natural Block}\label{p07:alg-directed-proof}
For~\eqref{p07:rr-P} we have $\nabla D=2U^*Y$, $g=CY+e$.
Taylor's formula gives
$D_{t+1}-D_t\leq-2\eta c\|U^*Y\|^2+
2\eta b_t\|U^*Y\|+(M\eta^2/2)\|g_t\|^2$.
We use $2b_t\|U^*Y\|\leq c\|U^*Y\|^2+b_t^2/c$
and the lower bound on $\|U^*Y\|^2$.
For closeness to a positively scaled map,
$\langle U^*u,Cu\rangle\geq(\lambda-\delta)\|Cu\|^2$,
$\|U^*u\|\leq(\lambda+\delta)\|Cu\|$,
$\|U^*u\|\geq(\lambda-\delta)\|Cu\|$.
For a natural block $U=LS_ZA_Z$;
from $u=Lv$ and $L^*L=d^2I$ we obtain the stated expressions for $U^*u$ and $Cu$.
The deviation of $S_Z$ from $(\mu+M)I/2$
is at most $(M-\mu)/2$; we apply the upper
and lower singular estimates of $A_Z^*$.
Also $\|U^*u\|\geq d\sigma\mu\|u\|$.
For $e=A_B^*z_B$ the scalar residual is estimated
through $d^2\|S_Zv\|\|A_ZA_B^*z_B\|\leq b_t\|U^*u\|$.
For a one-dimensional binary center with exact $Y=z/\sqrt2$,
$T=\sqrt2 I$, and $\lambda_s=2q(1-q)$, the relative norm
$\|(T^*A-U)^*u\|/\|U^*u\|=2/\lambda_s-1\geq3$
excludes the norm condition with $\rho<1$,
although the directions of the gradients are consistent.
The scalar condition admits such a difference of scales.

\subsection{From the Common Error to Individual Acts and Their Composition}
\label{p07:main-accommodation-estimates}

We complete the proof of Theorem~\ref{ltint:p07:main-accommodation}.
We use its notation and the convergence obtained in the text,
$\widehat D_t\to0$.

\emph{From the mean error to each act.}
Set $\omega_*=\min_{h,j}\omega_{hj}>0$.
From~\eqref{p07:asym-individual} we obtain
\[
 \max_{h,j}\|y_{hj}(\theta_t)\|^2
 \leq D_t/\omega_*\leq \widehat D_t/\omega_*\longrightarrow0 .
\]
As soon as $\widehat D_t<\omega_*$, a unit failure flag is impossible
in any trial. From this step on, all required records
are traceable, the reads and transfers are admissible, and the statuses
of definiteness are correct. For a direct check in the ports of the recipient,
from the normalization of Subsection~\ref{p07:asymptotic} it follows that
\[
 \delta_{hj,t}^2\leq \frac{\widehat D_t}{\omega_*-\widehat D_t}.
\]
For a probabilistic check, the square of the Euclidean distance
between the joint laws does not exceed $2\widehat D_t/\omega_*$.
For an indirect check, the responses of the actual and the reference records
converge to one target signature. The uniform stability
of the reverse distinction on the admissible image gives the approach
of the records themselves.

\emph{Distinguishability and composition.}
If at one place the representations of two different classes approached each other
along some subsequence, then on a separating probe
by uniform continuity the responses of the common
reader would also approach each other. Meanwhile their distance is bounded away from zero, since
the errors of both responses vanish and the gap between the targets is positive.
Thus the classes remain distinguishable.

Consider now two successive acts. In the trial of the second
act, its argument is the record actually obtained
after the first act and transfer. The estimate in the ports of the recipient
applies to this argument, and the estimate of the next output
to the computation with this same argument. At each step the
shared roles and the other necessary data have also been verified. Thus
on the recursively reached states the limiting analogue of
the composition step of Theorem~\ref{ltint:p07:g2-06} is proved. Repeating
the argument along a finite history, we obtain~\eqref{p07:asym-hom}
on all its reached states. In this way all the requirements of
Definition~\ref{ltint:p07:asym-limit} are fulfilled.

\bibliographystyle{unsrtnat}
\clearpage
\phantomsection
\addcontentsline{toc}{section}{\refname}
\begingroup
\raggedright
\bibliography{references}

\begin{thebibliography}{331}
\providecommand{\natexlab}[1]{#1}
\providecommand{\url}[1]{\texttt{#1}}
\expandafter\ifx\csname urlstyle\endcsname\relax
  \providecommand{\doi}[1]{doi: #1}\else
  \providecommand{\doi}{doi: \begingroup \urlstyle{rm}\Url}\fi

\bibitem[Geiger et~al.(2021)Geiger, Lu, Icard, and Potts]{c5-geiger}
Atticus Geiger, Hanson Lu, Thomas Icard, and Christopher Potts.
\newblock Causal abstractions of neural networks.
\newblock In \emph{Advances in Neural Information Processing Systems}, volume~34, 2021.
\newblock \href{https://arxiv.org/abs/2106.02997}{arXiv:2106.02997}.

\bibitem[Lindsey et~al.(2025)Lindsey, Gurnee, Ameisen, Chen, Pearce, Turner, Citro, Abrahams, Carter, Hosmer, Marcus, Sklar, Templeton, Bricken, McDougall, Cunningham, Henighan, Jermyn, Jones, Persic, Qi, Thompson, Zimmerman, Rivoire, Conerly, Olah, and Batson]{pci-lindsey2025biology}
Jack Lindsey, Wes Gurnee, Emmanuel Ameisen, Brian Chen, Adam Pearce, Nicholas~L. Turner, Craig Citro, David Abrahams, Shan Carter, Basil Hosmer, Jonathan Marcus, Michael Sklar, Adly Templeton, Trenton Bricken, Callum McDougall, Hoagy Cunningham, Thomas Henighan, Adam Jermyn, Andy Jones, Andrew Persic, Zhenyi Qi, T.~Ben Thompson, Sam Zimmerman, Kelley Rivoire, Thomas Conerly, Chris Olah, and Joshua Batson.
\newblock On the biology of a large language model.
\newblock Transformer Circuits Thread, 2025.
\newblock URL \url{https://transformer-circuits.pub/2025/attribution-graphs/biology.html}.

\bibitem[Grenander(2007)]{grenander2007}
Ulf Grenander.
\newblock Patterns of thought.
\newblock \url{https://www.dam.brown.edu/ptg/REPORTS/Mind-mod.pdf}, 2007.
\newblock Version 8, October.

\bibitem[Piaget(1952)]{ltint-piaget1952}
Jean Piaget.
\newblock \emph{The Origins of Intelligence in Children}.
\newblock International Universities Press, 1952.
\newblock \doi{10.1037/11494-000}.
\newblock Translated by Margaret Cook.

\bibitem[Khanzadeh et~al.(2026)Khanzadeh, Platnick, Alirezaie, and Rahnama]{c5-khanzadeh}
Sourena Khanzadeh, Daniel Platnick, Marjan Alirezaie, and Hossein Rahnama.
\newblock Certifying interventional agreement among observationally equivalent causal models.
\newblock \href{https://arxiv.org/abs/2609.32247}{arXiv:2609.32247}, 2026.
\newblock \url{https://doi.org/10.48550/arxiv.2609.32247}.

\bibitem[Kracht(2006)]{kracht2006}
Marcus Kracht.
\newblock Partial algebras, meaning categories and algebraization.
\newblock \emph{Theoretical Computer Science}, 354\penalty0 (1):\penalty0 131--141, 2006.
\newblock \doi{10.1016/j.tcs.2005.11.011}.
\newblock Author version: \url{https://wwwhomes.uni-bielefeld.de/~mkracht/html/amilp-tcs.pdf}.

\bibitem[Wang and Wang(2026)]{p03-wang2026gauge}
Hong Wang and Kelly Wang.
\newblock Complete characterization of gauge symmetries in transformer architectures.
\newblock In \emph{Proceedings of the NeurIPS Workshops on Symmetry and Geometry in Neural Representations}, volume 282 of \emph{Proceedings of Machine Learning Research}, pages 622--663, 2026.
\newblock Definitions and sufficient transformations checked in the OpenReview version, \url{https://openreview.net/pdf?id=KrkbYbK0cH}.

\bibitem[Konda(2026{\natexlab{a}})]{p03-konda2026}
Pranav~Venkata Konda.
\newblock Identifiability of {LLaMA}-style decoders.
\newblock \url{https://arxiv.org/abs/2612.02679v1}, 2026{\natexlab{a}}.
\newblock arXiv:2612.02679v1, 1 December 2026; \url{https://doi.org/10.48550/arxiv.2612.02679}.

\bibitem[Geiger et~al.(2025)Geiger, Ibeling, Zur, Chaudhary, Chauhan, Huang, Arora, Wu, Goodman, Potts, and Icard]{p03b-geiger2025}
Atticus Geiger, Duligur Ibeling, Amir Zur, Maheep Chaudhary, Sonakshi Chauhan, Jing Huang, Aryaman Arora, Zhengxuan Wu, Noah Goodman, Christopher Potts, and Thomas Icard.
\newblock Causal abstraction: A theoretical foundation for mechanistic interpretability.
\newblock \emph{Journal of Machine Learning Research}, 26\penalty0 (83):\penalty0 1--64, 2025.
\newblock \url{https://www.jmlr.org/papers/v26/23-0058.html}.

\bibitem[Hadad et~al.(2026)Hadad, Katz, and Bassan]{p06-hadad2026}
Itamar Hadad, Guy Katz, and Shahaf Bassan.
\newblock Formal mechanistic interpretability: Automated circuit discovery with provable guarantees.
\newblock In \emph{International Conference on Learning Representations}, 2026.
\newblock arXiv:2602.16823v1.

\bibitem[An and Du(2026)]{p07-an2026}
Zhiyu An and Wan Du.
\newblock Representational homomorphism predicts and improves compositional generalization in transformer language model.
\newblock \url{https://arxiv.org/abs/2601.18858v2}, 2026.
\newblock 24 March 2026, Sections 3.2--3.5; \url{https://doi.org/10.48550/arxiv.2601.18858}.

\bibitem[Grenander(1997)]{grenander1997}
Ulf Grenander.
\newblock Geometries of knowledge.
\newblock \emph{Proceedings of the National Academy of Sciences}, 94\penalty0 (3):\penalty0 783--789, 1997.
\newblock \doi{10.1073/pnas.94.3.783}.

\bibitem[Rumelhart et~al.(1986)Rumelhart, Hinton, and Williams]{c5-rumelhart}
David~E. Rumelhart, Geoffrey~E. Hinton, and Ronald~J. Williams.
\newblock Learning representations by back-propagating errors.
\newblock \emph{Nature}, 323:\penalty0 533--536, 1986.
\newblock \href{https://doi.org/10.1038/323533a0}{doi:10.1038/323533a0}.

\bibitem[Lippl and Lindsey(2024)]{p07-lippl2024}
Samuel Lippl and Jack Lindsey.
\newblock Inductive biases of multi-task learning and finetuning: multiple regimes of feature reuse.
\newblock In \emph{Advances in Neural Information Processing Systems 37}, 2024.
\newblock \doi{10.52202/079017-3771}.

\bibitem[Li et~al.(2024)Li, Huang, Ildiz, Singh~Rawat, and Oymak]{pci-li2024mechanics}
Yingcong Li, Yixiao Huang, Muhammed~E. Ildiz, Ankit Singh~Rawat, and Samet Oymak.
\newblock Mechanics of next token prediction with self-attention.
\newblock In \emph{Proceedings of the 27th International Conference on Artificial Intelligence and Statistics}, volume 238 of \emph{Proceedings of Machine Learning Research}, pages 685--693, 2024.
\newblock URL \url{https://proceedings.mlr.press/v238/li24f.html}.

\bibitem[Merullo et~al.(2024)Merullo, Eickhoff, and Pavlick]{pci-merullo2024reuse}
Jack Merullo, Carsten Eickhoff, and Ellie Pavlick.
\newblock Circuit component reuse across tasks in transformer language models.
\newblock In \emph{International Conference on Learning Representations}, 2024.
\newblock \doi{10.48550/arXiv.2310.08744}.
\newblock URL \url{https://arxiv.org/abs/2310.08744}.
\newblock arXiv:2310.08744.

\bibitem[Varma et~al.(2023)Varma, Shah, Kenton, Kram{\'a}r, and Kumar]{pci-varma2023efficiency}
Vikrant Varma, Rohin Shah, Zachary Kenton, J{\'a}nos Kram{\'a}r, and Ramana Kumar.
\newblock Explaining grokking through circuit efficiency, 2023.
\newblock URL \url{https://arxiv.org/abs/2309.02390}.
\newblock arXiv:2309.02390. DOI: \url{https://doi.org/10.48550/arXiv.2309.02390}.

\bibitem[Rydel(2026)]{pci-rydel2026spectral}
Hugo Rydel.
\newblock A spectral theory of compositional learning, 2026.
\newblock URL \url{https://arxiv.org/abs/2609.33708v1}.
\newblock arXiv:2609.33708v1. DOI: \url{https://doi.org/10.48550/arXiv.2609.33708}.

\bibitem[Stolcke(1995)]{ltint-ladder-stolcke1995}
Andreas Stolcke.
\newblock An efficient probabilistic context-free parsing algorithm that computes prefix probabilities.
\newblock \emph{Computational Linguistics}, 21\penalty0 (2):\penalty0 165--201, 1995.
\newblock URL \url{https://aclanthology.org/J95-2002/}.

\bibitem[Elhage et~al.(2022)]{p06-elhage2022}
Nelson Elhage et~al.
\newblock Toy models of superposition, 2022.
\newblock arXiv:2209.10652; \url{https://doi.org/10.48550/arXiv.2209.10652}.

\bibitem[Shai et~al.(2026)Shai, Amdahl-Culleton, Christensen, Bigelow, Rosas, Boyd, Alt, Ray, and Riechers]{pci-shai2026factored}
Adam Shai, Loren Amdahl-Culleton, Casper~L. Christensen, Henry~R. Bigelow, Fernando Rosas, Alexander Boyd, Eric~A. Alt, Kyle~J. Ray, and Paul~M. Riechers.
\newblock Transformers learn factored representations.
\newblock In \emph{Proceedings of the 43rd International Conference on Machine Learning}, volume 306 of \emph{Proceedings of Machine Learning Research}, pages 109734--109764, 2026.
\newblock URL \url{https://proceedings.mlr.press/v306/shai26a.html}.

\bibitem[Andreas(2019)]{ltint-andreas2019}
Jacob Andreas.
\newblock Measuring compositionality in representation learning.
\newblock In \emph{International Conference on Learning Representations}, 2019.
\newblock \url{https://arxiv.org/abs/1902.07181}.

\bibitem[Wang et~al.(2026)Wang, Minegishi, Zhang, Cao, and Matsuo]{c5-wang}
Ru~Wang, Gouki Minegishi, Yivan Zhang, Qi~Cao, and Yutaka Matsuo.
\newblock When do two hops suffice? {Learning} reusable composition in looped transformers.
\newblock \href{https://arxiv.org/abs/2612.15632}{arXiv:2612.15632}, 2026.
\newblock \url{https://doi.org/10.48550/arxiv.2612.15632}.

\bibitem[Pruthi et~al.(2026)Pruthi, Yuan, D'Amour, and Jensen]{pci-pruthi2026equivalence}
Purva Pruthi, Andrew Yuan, Alexander D'Amour, and David Jensen.
\newblock Evaluating compositional generalization in transformers: The role of composition equivalence and module coverage, 2026.
\newblock URL \url{https://arxiv.org/abs/2611.13498v2}.
\newblock arXiv:2611.13498v2. DOI: \url{https://doi.org/10.48550/arXiv.2611.13498}.

\bibitem[Shtern(2007)]{p07-shtern2007}
A.~I. Shtern.
\newblock Finite-dimensional quasirepresentations of connected {L}ie groups and {M}ishchenko's conjecture.
\newblock \emph{Fundamental'naya i Prikladnaya Matematika}, 13\penalty0 (7):\penalty0 85--225, 2007.
\newblock URL \url{https://www.mathnet.ru/rus/fpm1096}.
\newblock In Russian. P.~210, Definition~4.1.3.

\bibitem[Sprunger and Jacobs(2019)]{p00-sprunger2019calculus}
David Sprunger and Bart Jacobs.
\newblock The differential calculus of causal functions.
\newblock arXiv:1904.10611v1, 2019.
\newblock URL \url{https://arxiv.org/abs/1904.10611v1}.
\newblock \url{https://doi.org/10.48550/arxiv.1904.10611}.

\bibitem[Sprunger and Katsumata(2019)]{p00-sprunger2019delayed}
David Sprunger and Shin-ya Katsumata.
\newblock Differentiable causal computations via delayed trace.
\newblock In \emph{Proceedings of the 34th Annual ACM/IEEE Symposium on Logic in Computer Science}, pages 1--12, 2019.
\newblock \doi{10.1109/LICS.2019.8785670}.
\newblock arXiv:1903.01093.

\bibitem[Vaswani et~al.(2017)Vaswani, Shazeer, Parmar, Uszkoreit, Jones, Gomez, Kaiser, and Polosukhin]{b7-attention}
Ashish Vaswani, Noam Shazeer, Niki Parmar, Jakob Uszkoreit, Llion Jones, Aidan~N. Gomez, {\L}ukasz Kaiser, and Illia Polosukhin.
\newblock Attention is all you need.
\newblock In \emph{Advances in Neural Information Processing Systems 30}, 2017.
\newblock \url{https://arxiv.org/abs/1706.03762}.

\bibitem[Shaw et~al.(2018)Shaw, Uszkoreit, and Vaswani]{p00-shaw2018relative}
Peter Shaw, Jakob Uszkoreit, and Ashish Vaswani.
\newblock Self-attention with relative position representations.
\newblock In \emph{Proceedings of the 2018 Conference of the North American Chapter of the Association for Computational Linguistics: Human Language Technologies, Volume 2 (Short Papers)}, pages 464--468, 2018.
\newblock \doi{10.18653/v1/n18-2074}.
\newblock URL \url{https://arxiv.org/abs/1803.02155}.
\newblock arXiv:1803.02155.

\bibitem[Su et~al.(2024)Su, Ahmed, Lu, Pan, Bo, and Liu]{p00-su2024roformer}
Jianlin Su, Murtadha Ahmed, Yu~Lu, Shengfeng Pan, Wen Bo, and Yunfeng Liu.
\newblock {RoFormer}: Enhanced transformer with rotary position embedding.
\newblock \emph{Neurocomputing}, 568:\penalty0 127063, 2024.
\newblock \doi{10.1016/j.neucom.2023.127063}.
\newblock URL \url{https://arxiv.org/abs/2104.09864}.
\newblock arXiv:2104.09864.

\bibitem[Press et~al.(2022)Press, Smith, and Lewis]{p00-press2022alibi}
Ofir Press, Noah~A. Smith, and Mike Lewis.
\newblock Train short, test long: Attention with linear biases enables input length extrapolation.
\newblock In \emph{International Conference on Learning Representations}, 2022.
\newblock URL \url{https://arxiv.org/abs/2108.12409}.
\newblock arXiv:2108.12409.

\bibitem[Tsai et~al.(2019)Tsai, Bai, Yamada, Morency, and Salakhutdinov]{p00-tsai2019dissection}
Yao-Hung~Hubert Tsai, Shaojie Bai, Makoto Yamada, Louis-Philippe Morency, and Ruslan Salakhutdinov.
\newblock Transformer dissection: An unified understanding for transformer's attention via the lens of kernel.
\newblock In \emph{Proceedings of the 2019 Conference on Empirical Methods in Natural Language Processing}, 2019.
\newblock \doi{10.18653/v1/d19-1443}.
\newblock URL \url{https://arxiv.org/abs/1908.11775}.
\newblock arXiv:1908.11775.

\bibitem[Vuckovic et~al.(2020)Vuckovic, Baratin, and Tachet~des Combes]{p06-vuckovic2020}
James Vuckovic, Aristide Baratin, and Remi Tachet~des Combes.
\newblock A mathematical theory of attention, 2020.
\newblock arXiv:2007.02876v2; \url{https://doi.org/10.48550/arXiv.2007.02876}.

\bibitem[Ainslie et~al.(2023)Ainslie, Lee-Thorp, de~Jong, Zemlyanskiy, Lebr{\'o}n, and Sanghai]{p00-ainslie2023gqa}
Joshua Ainslie, James Lee-Thorp, Michiel de~Jong, Yury Zemlyanskiy, Federico Lebr{\'o}n, and Sumit Sanghai.
\newblock {GQA}: Training generalized multi-query transformer models from multi-head checkpoints.
\newblock In \emph{Proceedings of the 2023 Conference on Empirical Methods in Natural Language Processing}, 2023.
\newblock \doi{10.18653/v1/2023.emnlp-main.298}.
\newblock URL \url{https://arxiv.org/abs/2305.13245}.
\newblock arXiv:2305.13245.

\bibitem[Shazeer(2019)]{p00-shazeer2019mqa}
Noam Shazeer.
\newblock Fast transformer decoding: One write-head is all you need.
\newblock arXiv:1911.02150, 2019.
\newblock URL \url{https://arxiv.org/abs/1911.02150}.
\newblock \url{https://doi.org/10.48550/arxiv.1911.02150}.

\bibitem[Zhang and Sennrich(2019)]{b7-rms}
Biao Zhang and Rico Sennrich.
\newblock Root mean square layer normalization, 2019.
\newblock \url{https://arxiv.org/abs/1910.07467v1}; \url{https://doi.org/10.48550/arxiv.1910.07467}.

\bibitem[Ba et~al.(2016)Ba, Kiros, and Hinton]{p00-ba2016layernorm}
Jimmy~Lei Ba, Jamie~Ryan Kiros, and Geoffrey~E. Hinton.
\newblock Layer normalization.
\newblock arXiv:1607.06450, 2016.
\newblock URL \url{https://arxiv.org/abs/1607.06450}.
\newblock \url{https://doi.org/10.48550/arxiv.1607.06450}.

\bibitem[Shazeer(2020)]{p00-shazeer2020glu}
Noam Shazeer.
\newblock {GLU} variants improve transformer.
\newblock arXiv:2002.05202, 2020.
\newblock URL \url{https://arxiv.org/abs/2002.05202}.
\newblock \url{https://doi.org/10.48550/arxiv.2002.05202}.

\bibitem[Xiong et~al.(2020)Xiong, Yang, He, Zheng, Zheng, Xing, Zhang, Lan, Wang, and Liu]{p00-xiong2020layernorm}
Ruibin Xiong, Yunchang Yang, Di~He, Kai Zheng, Shuxin Zheng, Chen Xing, Huishuai Zhang, Yanyan Lan, Liwei Wang, and Tie-Yan Liu.
\newblock On layer normalization in the transformer architecture.
\newblock In \emph{International Conference on Machine Learning}, 2020.
\newblock URL \url{https://arxiv.org/abs/2002.04745}.
\newblock arXiv:2002.04745.

\bibitem[Kazemnejad et~al.(2023)Kazemnejad, Padhi, Natesan~Ramamurthy, Das, and Reddy]{p07-kazemnejad2023}
Amirhossein Kazemnejad, Inkit Padhi, Karthikeyan Natesan~Ramamurthy, Payel Das, and Siva Reddy.
\newblock The impact of positional encoding on length generalization in transformers.
\newblock In \emph{Advances in Neural Information Processing Systems 36 (NeurIPS 2023)}, pages 24892--24928, 2023.
\newblock \doi{10.52202/075280-1082}.
\newblock Theorem~1 and Appendix~C.1 cited from \url{https://arxiv.org/abs/2305.19466v2}.

\bibitem[Yang and Chiang(2024)]{p00-yang2024counting}
Andy Yang and David Chiang.
\newblock Counting like transformers: Compiling temporal counting logic into softmax transformers.
\newblock In \emph{Conference on Language Modeling}, 2024.
\newblock \doi{10.52202/087200-0093}.
\newblock URL \url{https://arxiv.org/abs/2404.04393}.
\newblock arXiv:2404.04393v2.

\bibitem[Armenta and Jodoin(2020)]{p03-armenta2020}
Marco~Antonio Armenta and Pierre-Marc Jodoin.
\newblock The representation theory of neural networks.
\newblock \url{https://arxiv.org/abs/2007.12213v2}, 2020.
\newblock \url{https://doi.org/10.48550/arxiv.2007.12213}.

\bibitem[Ashkboos et~al.(2024)Ashkboos, Croci, do~Nascimento, Hoefler, and Hensman]{p03-ashkboos2024}
Saleh Ashkboos, Maximilian~L. Croci, Marcelo~Gennari do~Nascimento, Torsten Hoefler, and James Hensman.
\newblock {SliceGPT}: Compress large language models by deleting rows and columns.
\newblock In \emph{The Twelfth International Conference on Learning Representations (ICLR)}, 2024.
\newblock \url{https://arxiv.org/abs/2401.15024}.

\bibitem[Tran et~al.(2025)Tran, Vo, {An Nguyen The}, {Tho Tran Huu}, Nguyen-Nhat, Tran, Pham, and Nguyen]{p00-tran2025equivariant}
Viet-Hoang Tran, Thieu~N. Vo, {An Nguyen The}, {Tho Tran Huu}, Minh-Khoi Nguyen-Nhat, Thanh Tran, Duy-Tung Pham, and Tan~M. Nguyen.
\newblock Equivariant neural functional networks for transformers.
\newblock In \emph{International Conference on Learning Representations}, 2025.
\newblock URL \url{https://arxiv.org/abs/2410.04209v2}.
\newblock arXiv:2410.04209v2.

\bibitem[Brunner et~al.(2020)Brunner, Liu, Pascual, Richter, Ciaramita, and Wattenhofer]{p03-brunner2020}
Gino Brunner, Yang Liu, Dami{\'a}n Pascual, Oliver Richter, Massimiliano Ciaramita, and Roger Wattenhofer.
\newblock On identifiability in transformers.
\newblock \url{https://arxiv.org/abs/1908.04211}, 2020.
\newblock \url{https://doi.org/10.48550/arxiv.1908.04211}.

\bibitem[Pascanu et~al.(2013)Pascanu, Mikolov, and Bengio]{p00-pascanu2013difficulty}
Razvan Pascanu, Tomas Mikolov, and Yoshua Bengio.
\newblock On the difficulty of training recurrent neural networks.
\newblock In \emph{International Conference on Machine Learning}, volume~28 of \emph{Proceedings of Machine Learning Research}, pages 1310--1318, 2013.
\newblock URL \url{https://proceedings.mlr.press/v28/pascanu13.html}.

\bibitem[Sundararajan et~al.(2017)Sundararajan, Taly, and Yan]{p00-sundararajan2017axiomatic}
Mukund Sundararajan, Ankur Taly, and Qiqi Yan.
\newblock Axiomatic attribution for deep networks.
\newblock In \emph{International Conference on Machine Learning}, volume~70 of \emph{Proceedings of Machine Learning Research}, pages 3319--3328, 2017.
\newblock URL \url{https://proceedings.mlr.press/v70/sundararajan17a.html}.

\bibitem[Gao and Pavel(2018)]{p00-gao2018softmax}
Bolin Gao and Lacra Pavel.
\newblock On the properties of the softmax function with application in game theory and reinforcement learning.
\newblock arXiv:1704.00805v4, 2018.
\newblock URL \url{https://arxiv.org/abs/1704.00805v4}.
\newblock \url{https://doi.org/10.48550/arxiv.1704.00805}.

\bibitem[Hein and Andriushchenko(2017)]{p00-hein2017formal}
Matthias Hein and Maksym Andriushchenko.
\newblock Formal guarantees on the robustness of a classifier against adversarial manipulation.
\newblock In \emph{Advances in Neural Information Processing Systems}, volume~30, 2017.
\newblock URL \url{https://proceedings.neurips.cc/paper/2017/hash/e077e1a544eec4f0307cf5c3c721d944-Abstract.html}.

\bibitem[Malinin and Gales(2021)]{p00-malinin2021uncertainty}
Andrey Malinin and Mark Gales.
\newblock Uncertainty estimation in autoregressive structured prediction.
\newblock In \emph{International Conference on Learning Representations}, 2021.
\newblock URL \url{https://arxiv.org/abs/2002.07650v5}.
\newblock arXiv:2002.07650v5.

\bibitem[Abate et~al.(2014)Abate, Redig, and Tkachev]{p01-abate2014}
Alessandro Abate, Frank Redig, and Ilya Tkachev.
\newblock On the effect of perturbation of conditional probabilities in total variation.
\newblock \emph{Statistics \& Probability Letters}, 88:\penalty0 1--8, 2014.
\newblock \doi{10.1016/j.spl.2014.01.009}.

\bibitem[Roberts and Rosenthal(2013)]{p00-roberts2013couplings}
Gareth~O. Roberts and Jeffrey~S. Rosenthal.
\newblock A note on formal constructions of sequential conditional couplings.
\newblock \emph{Statistics \& Probability Letters}, 83\penalty0 (9):\penalty0 2073--2076, 2013.
\newblock \doi{10.1016/j.spl.2013.05.012}.

\bibitem[Cover and Thomas(2006)]{p00-cover2006elements}
Thomas~M. Cover and Joy~A. Thomas.
\newblock \emph{Elements of Information Theory}.
\newblock Wiley, 2 edition, 2006.
\newblock \doi{10.1002/047174882X}.

\bibitem[Madden et~al.(2025)Madden, Fox, and Thrampoulidis]{p00-madden2025next}
Liam Madden, Curtis Fox, and Christos Thrampoulidis.
\newblock Next-token prediction capacity: General upper bounds and a lower bound for transformers.
\newblock \emph{IEEE Transactions on Information Theory}, 71\penalty0 (9):\penalty0 7134--7148, 2025.
\newblock \doi{10.1109/TIT.2025.3584013}.
\newblock arXiv:2405.13718v3.

\bibitem[Yu et~al.(2025)Yu, Gao, and Zhang]{p00-yu2025memorization}
Lijia Yu, Xiao-Shan Gao, and Lijun Zhang.
\newblock Analyzing the power of chain of thought through memorization capabilities.
\newblock In \emph{Advances in Neural Information Processing Systems}, 2025.
\newblock \doi{10.52202/085713-1575}.
\newblock URL \url{https://arxiv.org/abs/2511.01190}.
\newblock arXiv:2511.01190.

\bibitem[Kajitsuka and Sato(2025)]{p00-kajitsuka2025optimal}
Tokio Kajitsuka and Issei Sato.
\newblock On the optimal memorization capacity of transformers.
\newblock In \emph{International Conference on Learning Representations (ICLR)}, 2025.
\newblock URL \url{https://arxiv.org/abs/2409.17677}.
\newblock arXiv:2409.17677v2.

\bibitem[Yang et~al.(2025)Yang, Watson, Xue, Bhattamishra, Llarena, Merrill, Ferreira, Svete, and Chiang]{p00-yang2025cookbook}
Andy Yang, Christopher Watson, Anton Xue, Satwik Bhattamishra, Jose Llarena, William Merrill, Emile Dos~Santos Ferreira, Anej Svete, and David Chiang.
\newblock The transformer cookbook.
\newblock arXiv:2510.00368, 2025.
\newblock URL \url{https://arxiv.org/abs/2510.00368}.
\newblock \url{https://doi.org/10.48550/arxiv.2510.00368}.

\bibitem[Climent~Vidal et~al.(2026)Climent~Vidal, Cosme~Ll{\'o}pez, Ruiz~Mora, and Vago~Marzal]{climent2026}
J.~Climent~Vidal, E.~Cosme~Ll{\'o}pez, R.~Ruiz~Mora, and M.~Vago~Marzal.
\newblock Higher-order many-sorted categorial algebras via generalized hep-derivors, 2026.
\newblock arXiv:2611.03553v2, \url{https://arxiv.org/abs/2611.03553v2}; \url{https://doi.org/10.48550/arxiv.2611.03553}.

\bibitem[Liang et~al.(2013)Liang, Jordan, and Klein]{liang2013}
Percy Liang, Michael~I. Jordan, and Dan Klein.
\newblock Learning dependency-based compositional semantics.
\newblock \emph{Computational Linguistics}, 39\penalty0 (2):\penalty0 389--446, 2013.
\newblock \doi{10.1162/COLI_a_00127}.

\bibitem[Chandra and Merlin(1977)]{chandra1977}
Ashok~K. Chandra and Philip~M. Merlin.
\newblock Optimal implementation of conjunctive queries in relational data bases.
\newblock In \emph{Proceedings of the Ninth Annual ACM Symposium on Theory of Computing}, pages 77--90, 1977.
\newblock \doi{10.1145/800105.803397}.

\bibitem[Dechter and Pearl(1987)]{dechter1987}
Rina Dechter and Judea Pearl.
\newblock Network-based heuristics for constraint-satisfaction problems.
\newblock \emph{Artificial Intelligence}, 34\penalty0 (1):\penalty0 1--38, 1987.
\newblock \doi{10.1016/0004-3702(87)90002-6}.

\bibitem[Dechter(1999)]{dechter1999}
Rina Dechter.
\newblock Bucket elimination: A unifying framework for reasoning.
\newblock \emph{Artificial Intelligence}, 113\penalty0 (1--2):\penalty0 41--85, 1999.
\newblock \doi{10.1016/s0004-3702(99)00059-4}.
\newblock \url{https://ics.uci.edu/~dechter/publications/r76A.pdf}.

\bibitem[Poole and Mackworth(2023)]{poole2023}
David~L. Poole and Alan~K. Mackworth.
\newblock \emph{Artificial Intelligence: Foundations of Computational Agents}.
\newblock Cambridge University Press, 3 edition, 2023.
\newblock \doi{10.1017/9781009258227}.
\newblock \url{https://artint.info/3e/html/ArtInt3e.Ch4.S5.html}.

\bibitem[Aji and McEliece(2000)]{p01-aji2000}
Srinivas~M. Aji and Robert~J. McEliece.
\newblock The generalized distributive law.
\newblock \emph{IEEE Transactions on Information Theory}, 46\penalty0 (2):\penalty0 325--343, 2000.
\newblock \doi{10.1109/18.825794}.

\bibitem[Kschischang et~al.(2001)Kschischang, Frey, and Loeliger]{p01-kschischang2001}
Frank~R. Kschischang, Brendan~J. Frey, and Hans-Andrea Loeliger.
\newblock Factor graphs and the sum-product algorithm.
\newblock \emph{IEEE Transactions on Information Theory}, 47\penalty0 (2):\penalty0 498--519, 2001.
\newblock \doi{10.1109/18.910572}.

\bibitem[Burris and Sankappanavar(1981)]{burris1981}
Stanley Burris and H.~P. Sankappanavar.
\newblock \emph{A Course in Universal Algebra}.
\newblock Springer, 1981.
\newblock \doi{10.1007/978-1-4613-8130-3}.
\newblock Millennium edition, \url{https://math.uwaterloo.ca/~snburris/htdocs/UALG/univ-algebra.pdf}.

\bibitem[Burmeister(1993)]{burmeister1993}
Peter Burmeister.
\newblock Partial algebras --- an introductory survey.
\newblock In I.~G. Rosenberg and G.~Sabidussi, editors, \emph{Algebras and Orders}, volume 389 of \emph{NATO ASI Series C}, pages 1--70. Kluwer Academic Publishers, 1993.
\newblock \doi{10.1007/978-94-017-0697-1_1}.

\bibitem[Hoffmann and Plump(1991)]{hoffmann1991}
Berthold Hoffmann and Detlef Plump.
\newblock Implementing term rewriting by jungle evaluation.
\newblock \emph{RAIRO -- Theoretical Informatics and Applications}, 25\penalty0 (5):\penalty0 445--472, 1991.
\newblock \doi{10.1051/ita/1991250504451}.
\newblock \url{https://www.numdam.org/item/ITA_1991__25_5_445_0/}.

\bibitem[Plump(1999)]{plump1999}
Detlef Plump.
\newblock Term graph rewriting.
\newblock In Hartmut Ehrig, Gregor Engels, Hans-J{\"o}rg Kreowski, and Grzegorz Rozenberg, editors, \emph{Handbook of Graph Grammars and Computing by Graph Transformation}, volume~2, pages 3--61. World Scientific, 1999.
\newblock \doi{10.1142/9789812815149_0001}.

\bibitem[Shieber et~al.(1990)Shieber, van Noord, Pereira, and Moore]{shieber1990}
Stuart~M. Shieber, Gertjan van Noord, Fernando C.~N. Pereira, and Robert~C. Moore.
\newblock Semantic-head-driven generation.
\newblock \emph{Computational Linguistics}, 16\penalty0 (1):\penalty0 30--42, 1990.
\newblock \url{https://aclanthology.org/J90-1004/}.

\bibitem[Libkin(2015)]{libkin2015}
Leonid Libkin.
\newblock How to define certain answers.
\newblock In \emph{Proceedings of the 24th International Joint Conference on Artificial Intelligence}, pages 4282--4287, 2015.
\newblock \url{https://ijcai.org/proceedings/2015/609}.

\bibitem[Climent~Vidal and Cosme~Ll{\'o}pez(2018)]{climent2018}
Juan Climent~Vidal and Enric Cosme~Ll{\'o}pez.
\newblock Congruence based proofs of the recognizability theorems for free many-sorted algebras.
\newblock \url{https://arxiv.org/abs/1808.08217v1}, 2018.
\newblock arXiv:1808.08217v1; journal version, J. Log. Comput. 30(2), 561--633, 2020, DOI: 10.1093/logcom/exz032; \url{https://doi.org/10.48550/arxiv.1808.08217}.

\bibitem[Nesin(2011)]{nesin2011}
Gabriela Asli~Rino Nesin.
\newblock Completing partial algebra models of term rewriting systems.
\newblock Master's thesis, University of Amsterdam, 2011.
\newblock MoL-2011-16, \url{https://eprints.illc.uva.nl/id/eprint/861/}.

\bibitem[Ro{\c{s}}u and Goguen(1998)]{rosu1998}
Grigore Ro{\c{s}}u and Joseph~A. Goguen.
\newblock Hidden congruent deduction.
\newblock In \emph{Proceedings of the Second International Workshop on First-Order Theorem Proving (FTP'98)}, pages 213--223, 1998.
\newblock \url{https://www.logic.at/ftp98/papers/rosu_goguen.pdf}.

\bibitem[Climent~Vidal and Cosme~Ll{\'o}pez(2016)]{climent2016}
J.~Climent~Vidal and E.~Cosme~Ll{\'o}pez.
\newblock Eilenberg theorems for many-sorted formations, 2016.
\newblock arXiv:1604.04792v1, \url{https://arxiv.org/abs/1604.04792v1}; \url{https://doi.org/10.48550/arxiv.1604.04792}.

\bibitem[Moore(1956)]{p01-moore1956}
Edward~F. Moore.
\newblock Gedanken-experiments on sequential machines.
\newblock In \emph{Automata Studies}, number~34 in Annals of Mathematics Studies, pages 129--154. Princeton University Press, 1956.
\newblock \doi{10.1515/9781400882618-006}.

\bibitem[Hopcroft(1971)]{p01-hopcroft1971}
John Hopcroft.
\newblock An $n\log n$ algorithm for minimizing states in a finite automaton.
\newblock In Zvi Kohavi and Azaria Paz, editors, \emph{Theory of Machines and Computations}, pages 189--196. Academic Press, 1971.
\newblock \doi{10.1016/b978-0-12-417750-5.50022-1}.

\bibitem[Kanellakis and Smolka(1990)]{p01-kanellakis1990}
Paris~C. Kanellakis and Scott~A. Smolka.
\newblock {CCS} expressions, finite state processes, and three problems of equivalence.
\newblock \emph{Information and Computation}, 86\penalty0 (1):\penalty0 43--68, 1990.
\newblock \doi{10.1016/0890-5401(90)90025-D}.

\bibitem[Blackburn et~al.(2001)Blackburn, de~Rijke, and Venema]{p01-blackburn2001}
Patrick Blackburn, Maarten de~Rijke, and Yde Venema.
\newblock \emph{Modal Logic}.
\newblock Number~53 in Cambridge Tracts in Theoretical Computer Science. Cambridge University Press, 2001.
\newblock \doi{10.1017/cbo9781107050884}.

\bibitem[Lee and Yannakakis(1996)]{p01-lee-yannakakis1996}
David Lee and Mihalis Yannakakis.
\newblock Principles and methods of testing finite state machines---a survey.
\newblock \emph{Proceedings of the IEEE}, 84\penalty0 (8):\penalty0 1090--1123, 1996.
\newblock \doi{10.1109/5.533956}.

\bibitem[Jaeger(2000)]{p01-jaeger2000}
Herbert Jaeger.
\newblock Observable operator models for discrete stochastic time series.
\newblock \emph{Neural Computation}, 12\penalty0 (6):\penalty0 1371--1398, 2000.
\newblock \doi{10.1162/089976600300015411}.

\bibitem[Carlyle and Paz(1971)]{p01-carlyle1971}
J.~W. Carlyle and A.~Paz.
\newblock Realizations by stochastic finite automata.
\newblock \emph{Journal of Computer and System Sciences}, 5\penalty0 (1):\penalty0 26--40, 1971.
\newblock \doi{10.1016/S0022-0000(71)80005-3}.

\bibitem[Fliess(1974)]{p01-fliess1974}
Michel Fliess.
\newblock Matrices de {H}ankel.
\newblock \emph{Journal de Math{\'e}matiques Pures et Appliqu{\'e}es}, 53:\penalty0 197--222, 1974.

\bibitem[Shalizi and Crutchfield(2001)]{p03-shalizi2001}
Cosma~Rohilla Shalizi and James~P. Crutchfield.
\newblock Computational mechanics: Pattern and prediction, structure and simplicity.
\newblock \url{https://arxiv.org/abs/cond-mat/9907176}, 2001.
\newblock \url{https://doi.org/10.48550/arxiv.cond-mat/9907176}.

\bibitem[Littman et~al.(2001)Littman, Sutton, and Singh]{p06-littman2001}
Michael~L. Littman, Richard~S. Sutton, and Satinder Singh.
\newblock Predictive representations of state.
\newblock In \emph{Advances in Neural Information Processing Systems}, 2001.

\bibitem[Wang and Dai(2026)]{g10-wang-dai2026}
Yi~Wang and Linglong Dai.
\newblock From source reconstruction to predictive state preservation: An information-theoretic framework for ai-native communication.
\newblock \url{https://arxiv.org/abs/2609.01131v1}, 2026.
\newblock \url{https://doi.org/10.48550/arxiv.2609.01131}.

\bibitem[Doob(1953)]{p01-doob1953}
J.~L. Doob.
\newblock \emph{Stochastic Processes}.
\newblock John Wiley \& Sons, New York, 1953.

\bibitem[Jelinek and Lafferty(1991)]{ltint-ladder-jelinek1991}
Frederick Jelinek and John~D. Lafferty.
\newblock Computation of the probability of initial substring generation by stochastic context-free grammars.
\newblock \emph{Computational Linguistics}, 17\penalty0 (3):\penalty0 315--353, 1991.
\newblock URL \url{https://aclanthology.org/J91-3004/}.

\bibitem[Bod(1992)]{ltint-ladder-bod1992}
Rens Bod.
\newblock A computational model of language performance: {Data Oriented Parsing}.
\newblock In \emph{COLING 1992}, 1992.
\newblock URL \url{https://aclanthology.org/C92-3126/}.

\bibitem[Kapatsinski(2023)]{ltint-ladder-kapatsinski2023}
Vsevolod Kapatsinski.
\newblock Understanding the roles of type and token frequency in usage-based linguistics.
\newblock In M.~Diaz-Campos and S.~Balasch, editors, \emph{The Handbook of Usage-Based Linguistics}. Wiley, 2023.
\newblock \doi{10.1002/9781119839859.ch5}.
\newblock Author's preprint consulted.

\bibitem[Hale(2001)]{ltint-ladder-hale2001}
John Hale.
\newblock A probabilistic {Earley} parser as a psycholinguistic model.
\newblock In \emph{NAACL 2001}, 2001.
\newblock \doi{10.3115/1073336.1073357}.
\newblock URL \url{https://aclanthology.org/N01-1021/}.

\bibitem[Levy(2008)]{ltint-ladder-levy2008}
Roger Levy.
\newblock Expectation-based syntactic comprehension.
\newblock \emph{Cognition}, 106\penalty0 (3):\penalty0 1126--1177, 2008.
\newblock \doi{10.1016/j.cognition.2007.05.006}.

\bibitem[Hoeffding(1948)]{p01-hoeffding1948}
Wassily Hoeffding.
\newblock A class of statistics with asymptotically normal distribution.
\newblock \emph{Annals of Mathematical Statistics}, 19\penalty0 (3):\penalty0 293--325, 1948.
\newblock \doi{10.1214/aoms/1177730196}.

\bibitem[Efron and Stein(1981)]{p01-efron1981}
Bradley Efron and Charles Stein.
\newblock The jackknife estimate of variance.
\newblock \emph{Annals of Statistics}, 9\penalty0 (3):\penalty0 586--596, 1981.
\newblock \doi{10.1214/aos/1176345462}.

\bibitem[Arora et~al.(2026)Arora, Liu, Bao, Sarfati, and Earls]{c4-arora}
Gurbir Arora, Toni J.~B. Liu, Jiajun Bao, Rapha{\"e}l Sarfati, and Christopher~J. Earls.
\newblock Causal and interpretable structures in {LLM} compositional tasks.
\newblock \url{https://arxiv.org/abs/2609.35970}, 2026.
\newblock \url{https://doi.org/10.48550/arxiv.2609.35970}.

\bibitem[Siegenthaler(1986)]{ltint-ladder-siegenthaler1986}
T.~Siegenthaler.
\newblock Design of combiners to prevent divide and conquer attacks.
\newblock In H.~C. Williams, editor, \emph{Advances in Cryptology --- {CRYPTO} '85}, volume 218 of \emph{Lecture Notes in Computer Science}, pages 273--279. Springer, 1986.
\newblock \doi{10.1007/3-540-39799-X_21}.

\bibitem[Ma and Anand(2026)]{g10-ma-anand2026}
Ellen Ma and Nikhil Anand.
\newblock Irreducible supervision enables compositional generalization in post-training.
\newblock \url{https://arxiv.org/abs/2611.38365v1}, 2026.
\newblock \url{https://doi.org/10.48550/arxiv.2611.38365}.

\bibitem[Knuth(1968)]{knuth1968}
Donald~E. Knuth.
\newblock Semantics of context-free languages.
\newblock \emph{Mathematical Systems Theory}, 2:\penalty0 127--145, 1968.
\newblock \doi{10.1007/BF01692511}.

\bibitem[Kornblith et~al.(2019)Kornblith, Norouzi, Lee, and Hinton]{p03-kornblith2019}
Simon Kornblith, Mohammad Norouzi, Honglak Lee, and Geoffrey Hinton.
\newblock Similarity of neural network representations revisited.
\newblock \url{https://proceedings.mlr.press/v97/kornblith19a.html}, 2019.

\bibitem[Harvey et~al.(2024)Harvey, Lipshutz, and Williams]{p03-harvey2024}
Sarah~E. Harvey, David Lipshutz, and Alex~H. Williams.
\newblock What representational similarity measures imply about decodable information.
\newblock \url{https://arxiv.org/abs/2411.08197v1}, 2024.
\newblock \url{https://doi.org/10.48550/arxiv.2411.08197}.

\bibitem[Godfrey et~al.(2022)Godfrey, Brown, Emerson, and Kvinge]{p03-godfrey2022}
Charles Godfrey, Davis Brown, Tegan Emerson, and Henry Kvinge.
\newblock On the symmetries of deep learning models and their internal representations.
\newblock \url{https://papers.neurips.cc/paper_files/paper/2022/hash/4df3510ad02a86d69dc32388d91606f8-Abstract-Conference.html}, 2022.
\newblock \url{https://doi.org/10.52202/068431-0864}.

\bibitem[Rosario~Freytes(2026)]{p03b-freytes2026v4}
Luis~F. Rosario~Freytes.
\newblock Architecture before the formula: Training-dependent computational semantics in transformers.
\newblock \url{https://arxiv.org/abs/2601.11618v4}, 2026.
\newblock Version 4, 11 October 2026, 117 pages; \url{https://doi.org/10.48550/arxiv.2601.11618}.

\bibitem[Crawley-Boevey(2015)]{p03-crawley2015}
William Crawley-Boevey.
\newblock Decomposition of pointwise finite-dimensional persistence modules.
\newblock \url{https://arxiv.org/abs/1210.0819}, 2015.
\newblock \url{https://doi.org/10.48550/arxiv.1210.0819}.

\bibitem[Jiang and Haghtalab(2025)]{p03-jiang2025}
Haozhe Jiang and Nika Haghtalab.
\newblock On surjectivity of neural networks: Can you elicit any behavior from your model?
\newblock \url{https://arxiv.org/abs/2508.19445v3}, 2025.
\newblock \url{https://doi.org/10.48550/arxiv.2508.19445}.

\bibitem[Behrmann et~al.(2019)Behrmann, Grathwohl, Chen, Duvenaud, and Jacobsen]{p03-behrmann2019}
Jens Behrmann, Will Grathwohl, Ricky T.~Q. Chen, David Duvenaud, and J{\"o}rn-Henrik Jacobsen.
\newblock Invertible residual networks.
\newblock \url{https://proceedings.mlr.press/v97/behrmann19a.html}, 2019.

\bibitem[Colbourn and Booth(1981)]{p03-colbourn1981}
Charles~J. Colbourn and Kellogg~S. Booth.
\newblock Linear time automorphism algorithms for trees, interval graphs, and planar graphs.
\newblock \url{https://doi.org/10.1137/0210015}, 1981.

\bibitem[Joyce(2011)]{p03-joyce2011}
Dominic Joyce.
\newblock An introduction to c-infinity schemes and c-infinity algebraic geometry.
\newblock \url{https://arxiv.org/abs/1104.4951}, 2011.
\newblock \url{https://doi.org/10.48550/arxiv.1104.4951}.

\bibitem[Sarangi et~al.(2026)Sarangi, Sverdlov, Dayan, Maron, and Dym]{p03-sarangi2026}
Soutrik Sarangi, Yonatan Sverdlov, Adir Dayan, Haggai Maron, and Nadav Dym.
\newblock Finite probes suffice: Identifiability and universality for weight-space learning.
\newblock \url{https://arxiv.org/abs/2609.33901v2}, 2026.
\newblock arXiv:2609.33901v2, 3 October 2026; \url{https://doi.org/10.48550/arxiv.2609.33901}.

\bibitem[Amir et~al.(2023)Amir, Gortler, Avni, Ravina, and Dym]{p03-amir2023}
Tal Amir, Steven~J. Gortler, Ilai Avni, Ravina Ravina, and Nadav Dym.
\newblock Neural injective functions for multisets, measures and graphs via a finite witness theorem.
\newblock In \emph{Advances in Neural Information Processing Systems}, volume~36, 2023.
\newblock \doi{10.52202/075280-1845}.

\bibitem[Horstmeyer and Atay(2016)]{p03-horstmeyer2016}
Leonhard Horstmeyer and Fatihcan~M. Atay.
\newblock Characterization of exact lumpability for vector fields on smooth manifolds.
\newblock \emph{Differential Geometry and its Applications}, 48:\penalty0 46--60, 2016.
\newblock \doi{10.1016/j.difgeo.2016.06.001}.

\bibitem[Sevetlidis(2026)]{p03-sevetlidis2026}
Vasileios Sevetlidis.
\newblock A fiber criterion for representation identifiability in supervised learning.
\newblock \url{https://arxiv.org/abs/2606.01092}, 2026.
\newblock arXiv:2606.01092v1; \url{https://doi.org/10.48550/arxiv.2606.01092}.

\bibitem[Nikolaou et~al.(2026)Nikolaou, Mencattini, Crisostomi, Santilli, Panagakis, and Rodol{\`a}]{p03-nikolaou2026}
Giorgos Nikolaou, Tommaso Mencattini, Donato Crisostomi, Andrea Santilli, Yannis Panagakis, and Emanuele Rodol{\`a}.
\newblock Language models are injective and hence invertible.
\newblock \url{https://arxiv.org/abs/2510.15511v3}, 2026.
\newblock \url{https://doi.org/10.48550/arxiv.2510.15511}.

\bibitem[von Strauss(2025)]{p03-strauss2025}
Mikael von Strauss.
\newblock Transformer injectivity \& geometric robustness -- analytic margins and bi-lipschitz uniformity of sequence-level hidden states.
\newblock \url{https://arxiv.org/abs/2511.14808v1}, 2025.
\newblock \url{https://doi.org/10.48550/arxiv.2511.14808}.

\bibitem[Sutter et~al.(2025)Sutter, Minder, Hofmann, and Pimentel]{p03-sutter2025}
Denis Sutter, Julian Minder, Thomas Hofmann, and Tiago Pimentel.
\newblock The non-linear representation dilemma: Is causal abstraction enough for mechanistic interpretability?
\newblock \url{https://arxiv.org/abs/2507.08802}, 2025.
\newblock \url{https://doi.org/10.48550/arxiv.2507.08802}.

\bibitem[Vla{\v c}i{\' c} and B{\" o}lcskei(2021)]{p03-vlacic2021}
Verner Vla{\v c}i{\' c} and Helmut B{\" o}lcskei.
\newblock Affine symmetries and neural network identifiability.
\newblock \url{https://arxiv.org/abs/2006.11727v2}, 2021.
\newblock \url{https://doi.org/10.48550/arxiv.2006.11727}.

\bibitem[Roeder et~al.(2021)Roeder, Metz, and Kingma]{p03-roeder2021}
Geoffrey Roeder, Luke Metz, and Diederik~P. Kingma.
\newblock On linear identifiability of learned representations.
\newblock \url{https://proceedings.mlr.press/v139/roeder21a.html}, 2021.

\bibitem[Nelson et~al.(2026)Nelson, Fumero, Karaletsos, and Locatello]{p03-nelson2026}
Walter Nelson, Marco Fumero, Theofanis Karaletsos, and Francesco Locatello.
\newblock Statistical and structural identifiability in representation learning.
\newblock \url{https://arxiv.org/abs/2603.11970v1}, 2026.
\newblock arXiv:2603.11970v1; \url{https://doi.org/10.48550/arxiv.2603.11970}.

\bibitem[Garcia(2026)]{p03-garcia2026}
Gabriel Garcia.
\newblock No free swap: Protocol-dependent layer redundancy in transformers.
\newblock \url{https://arxiv.org/abs/2605.16234v2}, 2026.
\newblock arXiv:2605.16234v2, 18 May 2026; \url{https://doi.org/10.48550/arxiv.2605.16234}.

\bibitem[Gel'fand and Ponomarev(1969)]{p03-gelfand1969}
I.~M. Gel'fand and V.~A. Ponomarev.
\newblock Remarks on the classification of a pair of commuting linear transformations in a finite-dimensional space.
\newblock \emph{Functional Analysis and Its Applications}, 3:\penalty0 325--326, 1969.

\bibitem[Belitskii and Sergeichuk(2003)]{p03-belitskii2003}
Genrich~R. Belitskii and Vladimir~V. Sergeichuk.
\newblock Complexity of matrix problems.
\newblock \emph{Linear Algebra and its Applications}, 361:\penalty0 203--222, 2003.
\newblock \doi{10.1016/s0024-3795(02)00391-9}.

\bibitem[Kim and Kim(2026)]{g10-kim2026}
Sunyeop Kim and Insung Kim.
\newblock Provably learning multi-head attention with queries.
\newblock \url{https://arxiv.org/abs/2608.03294v3}, 2026.
\newblock \url{https://doi.org/10.48550/arxiv.2608.03294}.

\bibitem[Karydas et~al.(2026)Karydas, Margaritis, and Leligou]{p03-karydas2026}
Dimitris Karydas, Dimosthenis Margaritis, and Helen~C. Leligou.
\newblock Context sufficiency in transformers: Information-theoretic limits, native functional dependence, representational accessibility, and predictive readout.
\newblock \url{https://doi.org/10.3390/computers15110769}, 2026.

\bibitem[G{\'a}cs and K{\"o}rner(1973)]{p03b-gacs1973}
Peter G{\'a}cs and J{\'a}nos K{\"o}rner.
\newblock Common information is far less than mutual information.
\newblock \emph{Problems of Control and Information Theory}, 2\penalty0 (2):\penalty0 149--162, 1973.
\newblock Section 2, Definition 5, p. 151; author archive: \url{https://cs-web.bu.edu/faculty/gacs/papers/commoninf.pdf}.

\bibitem[Delsol et~al.(2024)Delsol, Rioul, B{\'e}guinot, Rabiet, and Souloumiac]{p03b-delsol2024}
Idris Delsol, Olivier Rioul, Julien B{\'e}guinot, Victor Rabiet, and Antoine Souloumiac.
\newblock An information theoretic condition for perfect reconstruction.
\newblock \emph{Entropy}, 26\penalty0 (1):\penalty0 86, 2024.
\newblock \doi{10.3390/e26010086}.
\newblock DOI: 10.3390/e26010086; Proposition 19.

\bibitem[Karakasis and Saad(2026)]{p03b-karakasis2026}
Paris~A. Karakasis and Walid Saad.
\newblock From common information to canonical correlation analysis and beyond: Bridging information theory, signal processing, and machine learning.
\newblock \emph{Entropy}, 28\penalty0 (10):\penalty0 1161, 2026.
\newblock \doi{10.3390/e28101161}.

\bibitem[Gottwald and Braun(2026)]{p03b-gottwald2026}
Sebastian Gottwald and Daniel~A. Braun.
\newblock On the structure of information.
\newblock \url{https://arxiv.org/abs/2409.20331v4}, 2026.
\newblock Version 4, 10 October 2026; Definitions 1--2, Lemma 3 and Proposition 4; \url{https://doi.org/10.48550/arxiv.2409.20331}.

\bibitem[Ma et~al.(2026)Ma, Luo, Zhangji, Xiao, Gao, Wang, Wu, Li, Wei, and Zhang]{p03b-ma2026forked}
SiYuan Ma, Yiqin Luo, Zhangji, Canran Xiao, Albert Gao, Wei Wang, Qiwei Wu, Xinran Li, Jinfeng Wei, and Qixin Zhang.
\newblock Hidden apis in language models: Discovering reusable causal interfaces from forked futures.
\newblock \url{https://arxiv.org/abs/2607.27617v2}, 2026.
\newblock Version 2, 12 September 2026; Appendices C.1 and Q.1--Q.2, Eqs. (S1)--(S3); \url{https://doi.org/10.48550/arxiv.2607.27617}.

\bibitem[Achille and Soatto(2018)]{p03b-achille2018}
Alessandro Achille and Stefano Soatto.
\newblock Emergence of invariance and disentanglement in deep representations.
\newblock \emph{Journal of Machine Learning Research}, 19\penalty0 (50):\penalty0 1--34, 2018.
\newblock URL \url{https://jmlr.org/papers/volume19/17-646/17-646.pdf}.

\bibitem[Di~Poce et~al.(2026)Di~Poce, D'Acunto, Calvanese~Strinati, Barbarossa, and Di~Lorenzo]{p03b-dipoce2026}
Giuseppe Di~Poce, Gabriele D'Acunto, Emilio Calvanese~Strinati, Sergio Barbarossa, and Paolo Di~Lorenzo.
\newblock Causal semantic communications via constructive abstractions.
\newblock \url{https://arxiv.org/abs/2612.05427}, 2026.
\newblock First submitted 3 December 2026; Theorem 1, Eqs. (11)--(14); \url{https://doi.org/10.48550/arxiv.2612.05427}.

\bibitem[Chedid(2026)]{p03b-chedid2026}
Fouad~B. Chedid.
\newblock Toward a theoretical understanding of transformer attention: Bayesian estimation and predictive sufficiency.
\newblock \url{https://arxiv.org/abs/2611.30349v1}, 2026.
\newblock 23 November 2026; Sections 7.1, 7.3--7.4; \url{https://doi.org/10.48550/arxiv.2611.30349}.

\bibitem[Miao et~al.(2009)Miao, Zhao, Yao, Li, and Xu]{p03b-miao2009}
D.~Q. Miao, Y.~Zhao, Y.~Y. Yao, H.~X. Li, and F.~F. Xu.
\newblock Relative reducts in consistent and inconsistent decision tables of the pawlak rough set model.
\newblock \emph{Information Sciences}, 179:\penalty0 4140--4150, 2009.
\newblock \doi{10.1016/j.ins.2009.08.020}.

\bibitem[Bara{\'n}ski et~al.(2020)Bara{\'n}ski, Gutman, and {\'S}piewak]{p03b-baranski2020}
Krzysztof Bara{\'n}ski, Yonatan Gutman, and Adam {\'S}piewak.
\newblock A probabilistic takens theorem.
\newblock \emph{Nonlinearity}, 33, 2020.
\newblock \doi{10.1088/1361-6544/ab8fb8}.
\newblock arXiv v3, Theorems 1.4 and 3.1.

\bibitem[Stotz et~al.(2017)Stotz, Riegler, Agustsson, and B{\"o}lcskei]{p03b-stotz2017}
David Stotz, Erwin Riegler, Eirikur Agustsson, and Helmut B{\"o}lcskei.
\newblock Almost lossless analog signal separation and probabilistic uncertainty relations.
\newblock \emph{IEEE Transactions on Information Theory}, 63\penalty0 (9):\penalty0 5445--5460, 2017.
\newblock \doi{10.1109/TIT.2017.2711041}.

\bibitem[Alberti et~al.(2019)Alberti, B{\"o}lcskei, De~Lellis, Koliander, and Riegler]{p03b-alberti2019}
Giovanni Alberti, Helmut B{\"o}lcskei, Camillo De~Lellis, G{\"u}nther Koliander, and Erwin Riegler.
\newblock Lossless analog compression.
\newblock \emph{IEEE Transactions on Information Theory}, 65\penalty0 (11):\penalty0 7480--7513, 2019.
\newblock \doi{10.1109/TIT.2019.2923091}.

\bibitem[Faghihi and Saki(2026)]{p03b-faghihi2026}
Usef Faghihi and Amir Saki.
\newblock Causal inference for group-contaminated structured outcomes: observable quotients, lossless reduction and exact randomization inference.
\newblock \url{https://arxiv.org/abs/2608.11954v1}, 2026.
\newblock Theorems 2.1 and 2.4, Proposition 4.1; \url{https://doi.org/10.48550/arxiv.2608.11954}.

\bibitem[Nissen~Gonzalez et~al.(2026)Nissen~Gonzalez, Albuquerque, Wroe, Cohen, Smith, and Dooms]{p03b-nissen2026}
ML~Nissen~Gonzalez, Melwina Albuquerque, Laurence Wroe, Jacob~Meyer Cohen, Logan~Riggs Smith, and Thomas Dooms.
\newblock When are two networks the same? tensor similarity for mechanistic interpretability.
\newblock \url{https://arxiv.org/abs/2605.15183v1}, 2026.
\newblock 14 May 2026, Section 2.3 and Appendix A.1; \url{https://doi.org/10.48550/arxiv.2605.15183}.

\bibitem[Santos-Escriche et~al.(2026)Santos-Escriche, Engelmayer, Lin, and Jegelka]{g10-santos2026}
Eduardo Santos-Escriche, Valerie Engelmayer, Ya-Wei~Eileen Lin, and Stefanie Jegelka.
\newblock How do transformers learn to represent symmetries?
\newblock \url{https://arxiv.org/abs/2610.10305}, 2026.
\newblock \url{https://doi.org/10.48550/arxiv.2610.10305}.

\bibitem[Yao et~al.(2026)Yao, Li, and Liu]{p03b-yao2026group}
Louie~Hong Yao, Yuhao Li, and Shengchao Liu.
\newblock The linear representation hypothesis needs a group action.
\newblock \url{https://arxiv.org/abs/2609.27158v1}, 2026.
\newblock Definitions 3.1, 3.3--3.5; Proposition 4.3; \url{https://doi.org/10.48550/arxiv.2609.27158}.

\bibitem[Tran et~al.(2026)Tran, Bui, Trinh, Ngoc, and Nguyen]{p03b-tran2026attention}
Viet-Hoang Tran, Khanh~Vinh Bui, Van-Hoan Trinh, Tan~Lai Ngoc, and Tan~Minh Nguyen.
\newblock Functional equivalence in attention: A comprehensive study with applications to linear mode connectivity.
\newblock In \emph{Proceedings of the 43rd International Conference on Machine Learning}, volume 306 of \emph{Proceedings of Machine Learning Research}, pages 122044--122122, 2026.
\newblock URL \url{https://proceedings.mlr.press/v306/tran26d.html}.

\bibitem[Burmeister and Wojdy{\l}o(1992)]{p03b-burmeisterwojdylo1992}
Peter Burmeister and Boles{\l}aw Wojdy{\l}o.
\newblock The meaning of basic category theoretical notions in some categories of partial algebras. i.
\newblock \emph{Demonstratio Mathematica}, 25\penalty0 (3), 1992.
\newblock \doi{10.1515/dema-1992-0315}.
\newblock DOI: 10.1515/dema-1992-0315; pp. 583--585, 592--594.

\bibitem[Gauderis et~al.(2026)Gauderis, Dooms, Homer, Ayonrinde, and Wiggins]{p03b-gauderis2026}
Ward Gauderis, Thomas Dooms, Steven~T. Homer, Kola Ayonrinde, and Geraint~A. Wiggins.
\newblock From mechanistic to compositional interpretability.
\newblock \url{https://arxiv.org/abs/2605.08934v2}, 2026.
\newblock Version 2, 16 June 2026; Definitions 2.4, 3.1 and 4.1; \url{https://doi.org/10.48550/arxiv.2605.08934}.

\bibitem[Palumbo et~al.(2024)Palumbo, Mangal, Wang, Vijayakumar, P{\u{a}}s{\u{a}}reanu, and Jha]{p03b-palumbo2024}
Nils Palumbo, Ravi Mangal, Zifan Wang, Saranya Vijayakumar, Corina P{\u{a}}s{\u{a}}reanu, and Somesh Jha.
\newblock Mechanistically interpreting a transformer-based 2-sat solver: An axiomatic approach.
\newblock \url{https://arxiv.org/abs/2407.13594v1}, 2024.
\newblock Section 3, Axioms 1--4; \url{https://doi.org/10.48550/arxiv.2407.13594}.

\bibitem[Tikka(2026)]{p03b-tikka2026}
Santtu Tikka.
\newblock Validating identifying functionals across causal diagrams.
\newblock \url{https://arxiv.org/abs/2612.07232v1}, 2026.
\newblock Definitions 3.1--3.2, Lemma 4.1, Theorem 4.2; \url{https://doi.org/10.48550/arxiv.2612.07232}.

\bibitem[Lorenz and Tull(2026)]{p03b-lorenz2026}
Robin Lorenz and Sean Tull.
\newblock Causal and compositional abstraction.
\newblock \url{https://arxiv.org/abs/2602.16612}, 2026.
\newblock Definition 46, Proposition 47, Section 6 and Appendix A; \url{https://doi.org/10.48550/arxiv.2602.16612}.

\bibitem[Konda(2026{\natexlab{b}})]{p03b-konda2026normalized}
Pranav~Venkata Konda.
\newblock The identifiability and observability of deep normalized attention.
\newblock \url{https://arxiv.org/abs/2610.09620}, 2026{\natexlab{b}}.
\newblock 7 October 2026; Theorem 2, Appendix B.2; \url{https://doi.org/10.48550/arxiv.2610.09620}.

\bibitem[Appuswamy et~al.(2011)Appuswamy, Franceschetti, Karamchandani, and Zeger]{p03b-appuswamy2011}
Rathinakumar Appuswamy, Massimo Franceschetti, Nikhil Karamchandani, and Kenneth Zeger.
\newblock Network coding for computing: Cut-set bounds.
\newblock \emph{IEEE Transactions on Information Theory}, 57\penalty0 (2):\penalty0 1015--1030, 2011.
\newblock \doi{10.1109/TIT.2010.2095070}.

\bibitem[Charpenay et~al.(2024)Charpenay, Le~Treust, and Roumy]{p03b-charpenay2024}
Nicolas Charpenay, Ma{\"e}l Le~Treust, and Aline Roumy.
\newblock Side information design in zero-error coding for computing.
\newblock \emph{Entropy}, 26\penalty0 (4):\penalty0 338, 2024.
\newblock \doi{10.3390/e26040338}.

\bibitem[Almeida et~al.(2023)Almeida, Goulet-Ouellet, and Kl{\'i}ma]{ltint-alg-almeida2023}
Jorge Almeida, Herman Goulet-Ouellet, and Ond{\v{r}}ej Kl{\'i}ma.
\newblock What makes a {Stone} topological algebra profinite.
\newblock \emph{Algebra Universalis}, 84:\penalty0 6, 2023.
\newblock \doi{10.1007/s00012-023-00804-w}.

\bibitem[Rutten(2000)]{ltint-alg-rutten2000}
J.~J. M.~M. Rutten.
\newblock Universal coalgebra: a theory of systems.
\newblock \emph{Theoretical Computer Science}, 249\penalty0 (1):\penalty0 3--80, 2000.
\newblock \doi{10.1016/S0304-3975(00)00056-6}.

\bibitem[Paige and Tarjan(1987)]{ltint-alg-paige1987}
Robert Paige and Robert~E. Tarjan.
\newblock Three partition refinement algorithms.
\newblock \emph{SIAM Journal on Computing}, 16\penalty0 (6):\penalty0 973--989, 1987.
\newblock \doi{10.1137/0216062}.

\bibitem[Wolfer and Watanabe(2024)]{ltint-alg-wolfer2024}
Geoffrey Wolfer and Shun Watanabe.
\newblock Geometric aspects of data-processing of markov chains.
\newblock \emph{Transactions of Mathematics and Its Applications}, 8\penalty0 (1):\penalty0 tnae001, 2024.
\newblock \doi{10.1093/imatrm/tnae001}.

\bibitem[Brosnan(n.d.)]{p03b-brosnan-gsets}
Patrick Brosnan.
\newblock G-sets and the orbit-stabilizer theorem.
\newblock \url{https://math.umd.edu/~pbrosnan/notes/ugalg/sect0035.html}, n.d.
\newblock UMD 403, Undergraduate Algebra, Theorem 3.107.

\bibitem[Martinsson et~al.(2006)Martinsson, Rokhlin, and Tygert]{p03b-martinsson2006}
Per-Gunnar Martinsson, Vladimir Rokhlin, and Mark Tygert.
\newblock On interpolation and integration in finite-dimensional spaces of bounded functions.
\newblock \emph{Communications in Applied Mathematics and Computational Science}, 1\penalty0 (1):\penalty0 133--142, 2006.
\newblock \doi{10.2140/camcos.2006.1.133}.

\bibitem[Ahnouch and Elaachak(2026)]{p03b-ahnouch2026}
Mohammed Ahnouch and Lotfi Elaachak.
\newblock Interpolation is not invariance: Pair count is not coverage in transformation audits.
\newblock \url{https://arxiv.org/abs/2609.14870v1}, 2026.
\newblock 14 September 2026; Theorems 1 and 3, Proposition 4; \url{https://doi.org/10.48550/arxiv.2609.14870}.

\bibitem[O'Donnell(2014)]{p03b-odonnell2014}
Ryan O'Donnell.
\newblock \emph{Analysis of Boolean Functions}.
\newblock Cambridge University Press, 2014.
\newblock \doi{10.1017/CBO9781139814782}.
\newblock Theorem 1.5 and Facts 1.6--1.7, p. 7.

\bibitem[{The Stacks Project Authors}(n.d.)]{p03b-stacks0120}
{The Stacks Project Authors}.
\newblock The stacks project, section 12.19: Filtrations.
\newblock \url{https://stacks.math.columbia.edu/tag/0120}, n.d.
\newblock Definition 12.19.1 and Lemma 12.19.9; accessed 9 December 2026.

\bibitem[Kuo et~al.(2010)Kuo, Sloan, Wasilkowski, and Wo{\'z}niakowski]{p03b-kuo2010}
Frances~Y. Kuo, Ian~H. Sloan, Grzegorz~W. Wasilkowski, and Henryk Wo{\'z}niakowski.
\newblock On decompositions of multivariate functions.
\newblock \emph{Mathematics of Computation}, 79\penalty0 (270):\penalty0 953--966, 2010.
\newblock \doi{10.1090/S0025-5718-09-02319-9}.
\newblock Theorems 2.1 and 3.1; Example 2.3; author's extended version: \url{https://web.maths.unsw.edu.au/~fkuo/pubs/ksww09-decomp.pdf}.

\bibitem[Chastaing et~al.(2012)Chastaing, Gamboa, and Prieur]{p03b-chastaing2012}
Ga{\"e}lle Chastaing, Fabrice Gamboa, and Cl{\'e}mentine Prieur.
\newblock Generalized hoeffding-sobol decomposition for dependent variables---application to sensitivity analysis.
\newblock \emph{Electronic Journal of Statistics}, 6:\penalty0 2420--2448, 2012.
\newblock \doi{10.1214/12-ejs749}.
\newblock arXiv:1112.1788.

\bibitem[Il~Idrissi et~al.(2025)Il~Idrissi, Bousquet, Gamboa, Iooss, and Loubes]{p03b-ilidrissi2025}
Marouane Il~Idrissi, Nicolas Bousquet, Fabrice Gamboa, Bertrand Iooss, and Jean-Michel Loubes.
\newblock Hoeffding decomposition of functions of random dependent variables.
\newblock \emph{Journal of Multivariate Analysis}, 208:\penalty0 105444, 2025.
\newblock \doi{10.1016/j.jmva.2025.105444}.
\newblock Preprint arXiv:2310.06567, originally titled Hoeffding decomposition of black-box models with dependent inputs.

\bibitem[Ferrere et~al.(2026)Ferrere, Bousquet, Gamboa, and Loubes]{p03b-ferrere2026anova}
Baptiste Ferrere, Nicolas Bousquet, Fabrice Gamboa, and Jean-Michel Loubes.
\newblock Generalized functional anova: A complete theoretical framework.
\newblock \url{https://arxiv.org/abs/2605.18422v2}, 2026.
\newblock Version 2, 26 September 2026; \url{https://doi.org/10.48550/arxiv.2605.18422}.

\bibitem[Antarou~Ba et~al.(2024)Antarou~Ba, Melnyk, Wald, and Steidl]{p03b-ba2024}
Fatima Antarou~Ba, Oleh Melnyk, Christian Wald, and Gabriele Steidl.
\newblock Sparse additive function decompositions facing basis transforms.
\newblock \url{https://arxiv.org/abs/2403.15563v2}, 2024.
\newblock Theorems 2.1, 2.5--2.6 and Appendix A; \url{https://doi.org/10.48550/arxiv.2403.15563}.

\bibitem[Tal(2012)]{p03b-tal2012}
Avishay Tal.
\newblock Properties and applications of boolean function composition.
\newblock Technical Report TR12-163, Electronic Colloquium on Computational Complexity, 2012.
\newblock URL \url{https://eccc.weizmann.ac.il/report/2012/163/}.
\newblock Lemma 3.1, item 1, p. 7.

\bibitem[P{\^i}slar et~al.(2025)P{\^i}slar, Magliacane, and Geiger]{ltint-alg-pislar2025}
Theodora-Mara P{\^i}slar, Sara Magliacane, and Atticus Geiger.
\newblock Combining causal models for more accurate abstractions of neural networks.
\newblock In \emph{Proceedings of the Fourth Conference on Causal Learning and Reasoning}, volume 275 of \emph{Proceedings of Machine Learning Research}, pages 114--138, 2025.
\newblock URL \url{https://proceedings.mlr.press/v275/pislar25a.html}.

\bibitem[Rota(1964)]{p03b-rota1964}
Gian-Carlo Rota.
\newblock On the foundations of combinatorial theory i. theory of m{\"o}bius functions.
\newblock \emph{Zeitschrift f{\"u}r Wahrscheinlichkeitstheorie und Verwandte Gebiete}, 2:\penalty0 340--368, 1964.
\newblock \doi{10.1007/bf00531932}.

\bibitem[De~Lathauwer(2008)]{p03b-delathauwer2008}
Lieven De~Lathauwer.
\newblock Decompositions of a higher-order tensor in block terms---part ii: Definitions and uniqueness.
\newblock \emph{SIAM Journal on Matrix Analysis and Applications}, 30\penalty0 (3):\penalty0 1033--1066, 2008.
\newblock \doi{10.1137/070690729}.
\newblock DOI: 10.1137/070690729; Theorem 4.1, pp. 1044--1045.

\bibitem[Fang et~al.(2025)Fang, Huang, and Huang]{p03b-fang2025}
Lishan Fang, Hua-Lin Huang, and Jiayan Huang.
\newblock Simultaneous block diagonalization of a set of symmetric matrices via congruence.
\newblock \url{https://arxiv.org/abs/2503.01166v2}, 2025.
\newblock \url{https://doi.org/10.48550/arxiv.2503.01166}.

\bibitem[Cai and Li(2021)]{p03b-caili2021}
Yunfeng Cai and Ping Li.
\newblock Identification of matrix joint block diagonalization.
\newblock In \emph{Proceedings of the 24th International Conference on Artificial Intelligence and Statistics}, volume 130 of \emph{Proceedings of Machine Learning Research}, pages 1495--1503, 2021.
\newblock \url{https://proceedings.mlr.press/v130/cai21a.html}.

\bibitem[Domanov and De~Lathauwer(2020)]{p03b-domanov2020}
Ignat Domanov and Lieven De~Lathauwer.
\newblock On uniqueness and computation of the decomposition of a tensor into multilinear rank-{$(1,L_r,L_r)$} terms.
\newblock \emph{SIAM Journal on Matrix Analysis and Applications}, 41\penalty0 (2):\penalty0 747--803, 2020.
\newblock \doi{10.1137/18M1206849}.

\bibitem[Domanov et~al.(2024)Domanov, Vervliet, Evert, and De~Lathauwer]{p03b-domanov2024}
Ignat Domanov, Nico Vervliet, Eric Evert, and Lieven De~Lathauwer.
\newblock Decomposition of a tensor into multilinear rank-{$(M_r,N_r,\cdot)$} terms.
\newblock \emph{SIAM Journal on Matrix Analysis and Applications}, 45\penalty0 (3), 2024.
\newblock \doi{10.1137/23M1557246}.

\bibitem[Massidda et~al.(2026)Massidda, Bacciu, and Magliacane]{p03b-massidda2026mise}
Riccardo Massidda, Davide Bacciu, and Sara Magliacane.
\newblock Learning sufficient extensions of linear causal abstractions.
\newblock \url{https://arxiv.org/abs/2611.37190v1}, 2026.
\newblock Preprint, 27 November 2026; \url{https://doi.org/10.48550/arxiv.2611.37190}.

\bibitem[Beltr{\'a}n et~al.(2019)Beltr{\'a}n, Breiding, and Vannieuwenhoven]{p03b-beltran2019}
Carlos Beltr{\'a}n, Paul Breiding, and Nick Vannieuwenhoven.
\newblock Pencil-based algorithms for tensor rank decomposition are not stable.
\newblock \emph{SIAM Journal on Matrix Analysis and Applications}, 40\penalty0 (2):\penalty0 739--773, 2019.
\newblock \doi{10.1137/18M1200531}.

\bibitem[D{\"o}rfler et~al.(2018)D{\"o}rfler, Simpson-Porco, and Bullo]{p03b-dorfler2018}
Florian D{\"o}rfler, John~W. Simpson-Porco, and Francesco Bullo.
\newblock Electrical networks and algebraic graph theory: Models, properties, and applications.
\newblock \emph{Proceedings of the IEEE}, 106\penalty0 (5):\penalty0 977--1005, 2018.
\newblock \doi{10.1109/JPROC.2018.2821924}.
\newblock Section III.9; \url{https://www.control.utoronto.ca/~jwsimpson/papers/2017k/}.

\bibitem[Dickenstein and Tobis(2010)]{p03b-dickenstein2010}
Alicia Dickenstein and Enrique~A. Tobis.
\newblock Additive edge labelings.
\newblock \emph{Discrete Applied Mathematics}, 158\penalty0 (5):\penalty0 444--452, 2010.
\newblock \doi{10.1016/j.dam.2009.10.006}.

\bibitem[Lin(1991)]{p03b-lin1991}
Jianhua Lin.
\newblock Divergence measures based on the shannon entropy.
\newblock \emph{IEEE Transactions on Information Theory}, 37\penalty0 (1):\penalty0 145--151, 1991.
\newblock \doi{10.1109/18.61115}.
\newblock Equations (3.8), (3.14), (4.1).

\bibitem[Tops{\o}e(2000)]{p03b-topsoe2000}
Flemming Tops{\o}e.
\newblock Some inequalities for information divergence and related measures of discrimination.
\newblock \emph{IEEE Transactions on Information Theory}, 46\penalty0 (4):\penalty0 1602--1609, 2000.
\newblock \doi{10.1109/18.850703}.
\newblock Section II, equations (1), (4), (9); author-posted manuscript.

\bibitem[Tops{\o}e(2001)]{p03b-topsoe2001}
Flemming Tops{\o}e.
\newblock Basic concepts, identities and inequalities -- the toolkit of information theory.
\newblock \emph{Entropy}, 3\penalty0 (3):\penalty0 162--190, 2001.
\newblock \doi{10.3390/e3030162}.

\bibitem[Nielsen(2020)]{p03b-nielsen2020}
Frank Nielsen.
\newblock On a generalization of the jensen--shannon divergence and the jensen--shannon centroid.
\newblock \emph{Entropy}, 22\penalty0 (2):\penalty0 221, 2020.
\newblock \doi{10.3390/e22020221}.
\newblock Equation (121).

\bibitem[Penrose(1955)]{p03b-penrose1955}
Roger Penrose.
\newblock A generalized inverse for matrices.
\newblock \emph{Proceedings of the Cambridge Philosophical Society}, 51:\penalty0 406--413, 1955.
\newblock \doi{10.1017/S0305004100030401}.

\bibitem[Knyazev and Argentati(2006)]{p03b-knyazev2006}
Andrew~V. Knyazev and Merico~E. Argentati.
\newblock Majorization for changes in angles between subspaces, ritz values, and graph laplacian spectra.
\newblock \emph{SIAM Journal on Matrix Analysis and Applications}, 29\penalty0 (1):\penalty0 15--32, 2006.
\newblock \doi{10.1137/060649070}.
\newblock arXiv:math/0508591v3, 20 March 2006.

\bibitem[Wedin(1972)]{p03b-wedin1972}
Per-{\AA}ke Wedin.
\newblock Perturbation bounds in connection with singular value decomposition.
\newblock \emph{BIT}, 12:\penalty0 99--111, 1972.
\newblock \doi{10.1007/bf01932678}.
\newblock DOI: 10.1007/BF01932678.

\bibitem[Wang(2024)]{p03b-wang2024wedin}
Ke~Wang.
\newblock Analysis of singular subspaces under random perturbations.
\newblock \url{https://arxiv.org/abs/2403.09170}, 2024.
\newblock Theorem 2 (Wedin), Eq. (2); journal version Annals of Statistics, 2026; \url{https://doi.org/10.48550/arxiv.2403.09170}.

\bibitem[Woodruff(2014)]{p03b-woodruff2014}
David~P. Woodruff.
\newblock Sketching as a tool for numerical linear algebra.
\newblock \emph{Foundations and Trends in Theoretical Computer Science}, 10\penalty0 (1--2):\penalty0 1--157, 2014.
\newblock \doi{10.1561/0400000060}.
\newblock URL \url{https://arxiv.org/abs/1411.4357v3}.
\newblock Author preprint arXiv:1411.4357v3, 2015, Section 2.1 Definition 1 and Section 2.5.

\bibitem[Lin and Sinnamon(2012)]{p03b-lin-sinnamon2012}
Minghua Lin and Gord Sinnamon.
\newblock The generalized wielandt inequality in inner product spaces.
\newblock \emph{Eurasian Mathematical Journal}, 3\penalty0 (1):\penalty0 72--85, 2012.
\newblock URL \url{https://arxiv.org/abs/1201.6294}.

\bibitem[Zahm et~al.(2020)Zahm, Constantine, Prieur, and Marzouk]{p03b-zahm2020}
Olivier Zahm, Paul~G. Constantine, Cl{\'e}mentine Prieur, and Youssef~M. Marzouk.
\newblock Gradient-based dimension reduction of multivariate vector-valued functions.
\newblock \emph{SIAM Journal on Scientific Computing}, 42\penalty0 (1):\penalty0 A534--A558, 2020.
\newblock \doi{10.1137/18M1221837}.

\bibitem[Venkatesh and Kurapath(2026)]{p03b-venkatesh2026}
Sohan Venkatesh and Ashish~Mahendran Kurapath.
\newblock On the identifiability of steering vectors in large language models.
\newblock \url{https://arxiv.org/abs/2602.06801v1}, 2026.
\newblock 6 February 2026; linearized argument, Appendices B.2 and D.2; \url{https://doi.org/10.48550/arxiv.2602.06801}.

\bibitem[Zhang and Wang(2026)]{p03b-zhangwang2026patch}
Luyang Zhang and Jialu Wang.
\newblock When attribution patching lies: Diagnosis and a second-order correction.
\newblock \url{https://arxiv.org/abs/2606.09899v2}, 2026.
\newblock Version 2, 5 November 2026; \url{https://doi.org/10.48550/arxiv.2606.09899}.

\bibitem[Willoughby(2026)]{p03b-willoughby2026}
August Willoughby.
\newblock Espalier: Sparse causal interfaces from joint first-order geometry.
\newblock \url{https://arxiv.org/abs/2612.00450v1}, 2026.
\newblock Section 2.3, Eq. (7), Appendix A.5; \url{https://doi.org/10.48550/arxiv.2612.00450}.

\bibitem[Schiffman(2026)]{p03b-schiffman2026ace}
Joshua~S. Schiffman.
\newblock Transformers converge to invariant algorithmic cores.
\newblock \url{https://arxiv.org/abs/2602.22600v3}, 2026.
\newblock Version 3, 9 November 2026; \url{https://doi.org/10.48550/arxiv.2602.22600}.

\bibitem[Dasgupta et~al.(2026)Dasgupta, Tanvir, and Zhong]{p03b-dasgupta2026features}
Agnibh Dasgupta, Abdullah Tanvir, and Xin Zhong.
\newblock Invariant features in language models: Geometric characterization and model attribution.
\newblock \url{https://arxiv.org/abs/2605.06458v2}, 2026.
\newblock Version 2, 4 November 2026; \url{https://doi.org/10.48550/arxiv.2605.06458}.

\bibitem[Ay et~al.(2015)Ay, Jost, L{\^e}, and Schwachh{\"o}fer]{p03b-ay2017}
Nihat Ay, J{\"u}rgen Jost, H{\^o}ng~V{\^a}n L{\^e}, and Lorenz Schwachh{\"o}fer.
\newblock Parametrized measure models.
\newblock \url{https://arxiv.org/abs/1510.07305v3}, 2015.
\newblock Journal version: Bernoulli 24(3), 2018, 1692--1725; DOI: 10.3150/16-BEJ910; \url{https://doi.org/10.48550/arxiv.1510.07305}.

\bibitem[Dubey and M{\"u}ller(2020)]{p03b-dubey2020}
Paromita Dubey and Hans-Georg M{\"u}ller.
\newblock Functional models for time-varying random objects.
\newblock \emph{Journal of the Royal Statistical Society: Series B (Statistical Methodology)}, 82\penalty0 (2):\penalty0 275--327, 2020.
\newblock \doi{10.1111/rssb.12337}.

\bibitem[Grant and Wang(2026)]{p03b-grant2026}
Bryce Grant and Peng Wang.
\newblock Gluing local contexts into global meaning: A sheaf-theoretic decomposition of transformer representations.
\newblock \url{https://arxiv.org/abs/2610.17117v1}, 2026.
\newblock 12 October 2026; Proposition 3.1, Remarks 3.2--3.3, Appendix A.5; \url{https://doi.org/10.48550/arxiv.2610.17117}.

\bibitem[Szablewski and Masiak(2025)]{p03b-szablewski2025transport}
Andrzej Szablewski and Marek Masiak.
\newblock Activation transport operators.
\newblock \url{https://arxiv.org/abs/2508.17540v2}, 2025.
\newblock Version 2, 4 November 2025; \url{https://doi.org/10.48550/arxiv.2508.17540}.

\bibitem[Rischel and Weichwald(2021)]{p03b-rischel2021}
Eigil~F. Rischel and Sebastian Weichwald.
\newblock Compositional abstraction error and a category of causal models.
\newblock In \emph{Proceedings of the Thirty-Seventh Conference on Uncertainty in Artificial Intelligence}, volume 161 of \emph{Proceedings of Machine Learning Research}, pages 1013--1023, 2021.
\newblock URL \url{https://proceedings.mlr.press/v161/rischel21a.html}.

\bibitem[Keki{\'c} et~al.(2023)Keki{\'c}, Sch{\"o}lkopf, and Besserve]{p03b-kekic2023}
Armin Keki{\'c}, Bernhard Sch{\"o}lkopf, and Michel Besserve.
\newblock Targeted reduction of causal models.
\newblock \url{https://arxiv.org/abs/2311.18639v1}, 2023.
\newblock Proposition 3.1, Appendix B.1; \url{https://doi.org/10.48550/arxiv.2311.18639}.

\bibitem[Beckers et~al.(2020)Beckers, Eberhardt, and Halpern]{p03b-beckers2020}
Sander Beckers, Frederick Eberhardt, and Joseph~Y. Halpern.
\newblock Approximate causal abstractions.
\newblock In \emph{Proceedings of the 35th Uncertainty in Artificial Intelligence Conference}, volume 115 of \emph{Proceedings of Machine Learning Research}, pages 606--615, 2020.
\newblock URL \url{https://proceedings.mlr.press/v115/beckers20a.html}.

\bibitem[Zhang et~al.(2026{\natexlab{a}})Zhang, Wen, and Peng]{p03b-zhang2026trace}
Wancheng Zhang, Juan Wen, and Wanli Peng.
\newblock {TRACE}: Training-free activation-steered concept erasure for single-stream diffusion transformers.
\newblock \url{https://arxiv.org/abs/2612.10653v1}, 2026{\natexlab{a}}.
\newblock Section 3.4, equations (9)--(11); \url{https://doi.org/10.48550/arxiv.2612.10653}.

\bibitem[Rubenstein et~al.(2017)Rubenstein, Weichwald, Bongers, Mooij, Janzing, Grosse-Wentrup, and Sch{\"o}lkopf]{p03b-rubenstein2017}
Paul~K. Rubenstein, Sebastian Weichwald, Stephan Bongers, Joris~M. Mooij, Dominik Janzing, Moritz Grosse-Wentrup, and Bernhard Sch{\"o}lkopf.
\newblock Causal consistency of structural equation models.
\newblock In \emph{Proceedings of the 33rd Conference on Uncertainty in Artificial Intelligence}, pages 151--160, 2017.
\newblock URL \url{https://proceedings.mlr.press/r15/rubenstein-17a.html}.
\newblock Definition 3, Lemma 5 and Theorem 6.

\bibitem[Beckers and Halpern(2019)]{p03b-beckers2019}
Sander Beckers and Joseph~Y. Halpern.
\newblock Abstracting causal models.
\newblock In \emph{Proceedings of the AAAI Conference on Artificial Intelligence}, volume~33, pages 2678--2685, 2019.
\newblock \doi{10.1609/aaai.v33i01.33012678}.

\bibitem[Zhu et~al.(2026)Zhu, Garrido~Mejia, and Janzing]{p03b-zhu2026cca}
Yuchen Zhu, Sergio~Hernan Garrido~Mejia, and Dominik Janzing.
\newblock Constructive causal abstraction and a case study in mechanistic interpretability.
\newblock \url{https://arxiv.org/abs/2611.31795v1}, 2026.
\newblock Preprint, 24 November 2026; \url{https://doi.org/10.48550/arxiv.2611.31795}.

\bibitem[Zaghw et~al.(2026)Zaghw, Brendel, and Reizinger]{p03b-zaghw2026}
Karim Zaghw, Wieland Brendel, and Patrik Reizinger.
\newblock When do learned blocks preserve causal meaning? block identifiability and constructive causal abstractions.
\newblock \url{https://arxiv.org/abs/2610.18155v2}, 2026.
\newblock Version 2, 14 October 2026; Definitions 1--4 and Theorem 1; \url{https://doi.org/10.48550/arxiv.2610.18155}.

\bibitem[Nieuwenhuis and Oliveras(2005)]{p03b-nieuwenhuisoliveras2005}
Robert Nieuwenhuis and Albert Oliveras.
\newblock Proof-producing congruence closure.
\newblock In \emph{Rewriting Techniques and Applications}, 2005.
\newblock \doi{10.1007/978-3-540-32033-3_33}.
\newblock \url{https://www.cs.upc.edu/~oliveras/rta05.pdf}.

\bibitem[Kadu et~al.(2026)Kadu, Kalyanasundaram, and Krishnan]{p03b-kadu2026}
Ankush Kadu, Ananth Kalyanasundaram, and Aswanth Krishnan.
\newblock What can activation patching actually establish? reachable-state geometry and the limits of mechanistic evidence.
\newblock \url{https://arxiv.org/abs/2611.39166v1}, 2026.
\newblock 28 November 2026; Definition 1, Theorem 2, Proposition 3, Appendix B Proposition 5; \url{https://doi.org/10.48550/arxiv.2611.39166}.

\bibitem[Massidda et~al.(2023)Massidda, Geiger, Icard, and Bacciu]{p03b-massidda2023soft}
Riccardo Massidda, Atticus Geiger, Thomas Icard, and Davide Bacciu.
\newblock Causal abstraction with soft interventions.
\newblock In \emph{Proceedings of the Second Conference on Causal Learning and Reasoning}, volume 213 of \emph{Proceedings of Machine Learning Research}, pages 68--87, 2023.
\newblock URL \url{https://proceedings.mlr.press/v213/massidda23a.html}.
\newblock Section 5.3, Definition 11, Example 3, Appendix A.4.

\bibitem[Xia and Bareinboim(2025)]{p03b-xia2025lossy}
Kevin Xia and Elias Bareinboim.
\newblock Causal abstraction inference under lossy representations.
\newblock \url{https://arxiv.org/abs/2509.21607v1}, 2025.
\newblock \url{https://doi.org/10.48550/arxiv.2509.21607}.

\bibitem[Yu and Wang(2026)]{p03b-yu2026response}
Tianyi Yu and Lilin Wang.
\newblock Identifiability of counterfactual physical responses under partial observation.
\newblock \url{https://arxiv.org/abs/2612.13403v1}, 2026.
\newblock Version 1, 8 December 2026; \url{https://doi.org/10.48550/arxiv.2612.13403}.

\bibitem[Montanari et~al.(2022)Montanari, Duan, Aguirre, and Motter]{p03b-montanari2022}
Arthur~N. Montanari, Chao Duan, Luis~A. Aguirre, and Adilson~E. Motter.
\newblock Functional observability and target state estimation in large-scale networks.
\newblock \emph{Proceedings of the National Academy of Sciences}, 119:\penalty0 e2113750119, 2022.
\newblock \doi{10.1073/pnas.2113750119}.

\bibitem[Gonzalez-Soto(2026)]{p03b-gonzalez2026offline}
Mauricio Gonzalez-Soto.
\newblock Acting on an observational log: Offline reinforcement learning agents cannot identify what their actions cause from the log alone.
\newblock \url{https://arxiv.org/abs/2612.12016v1}, 2026.
\newblock Version 1, 7 December 2026; \url{https://doi.org/10.48550/arxiv.2612.12016}.

\bibitem[Che and Li(2026)]{p03b-che2026}
Tong Che and Yilong Li.
\newblock Does the model use the feature? separating steering from mechanism in llms.
\newblock \url{https://arxiv.org/abs/2610.07270v1}, 2026.
\newblock 5 October 2026; Sections 4.1 and 6; \url{https://doi.org/10.48550/arxiv.2610.07270}.

\bibitem[Basu Roy~Chowdhury et~al.(2025)Basu Roy~Chowdhury, Dubey, Beirami, Kidambi, Monath, Ahmed, and Chaturvedi]{p03b-chowdhury2025}
Somnath Basu Roy~Chowdhury, Avinava Dubey, Ahmad Beirami, Rahul Kidambi, Nicholas Monath, Amr Ahmed, and Snigdha Chaturvedi.
\newblock Fundamental limits of perfect concept erasure.
\newblock \url{https://arxiv.org/abs/2503.20098v1}, 2025.
\newblock Lemma 3.3 and Appendix A.2; \url{https://doi.org/10.48550/arxiv.2503.20098}.

\bibitem[Guerner et~al.(2025)Guerner, Liu, Svete, Warstadt, and Cotterell]{p03b-guerner2025}
Cl{\'e}ment Guerner, Tianyu Liu, Anej Svete, Alexander Warstadt, and Ryan Cotterell.
\newblock A geometric notion of causal probing.
\newblock \url{https://arxiv.org/abs/2307.15054v4}, 2025.
\newblock Version 4, 26 March 2025; Definitions 3.1--3.4; \url{https://doi.org/10.48550/arxiv.2307.15054}.

\bibitem[Zhang et~al.(2026{\natexlab{b}})Zhang, Cheng, Wang, and Liu]{p03b-zhang2026double}
Chi Zhang, Jingpu Cheng, Zhixian Wang, and Ping Liu.
\newblock Closed-form concept erasure via double projections.
\newblock \url{https://arxiv.org/abs/2604.10032v1}, 2026{\natexlab{b}}.
\newblock \url{https://doi.org/10.48550/arxiv.2604.10032}.

\bibitem[Gon{\c c}alves(2026)]{p03b-goncalves2026boxcox}
Rui Gon{\c c}alves.
\newblock On the structural distortion induced by the inverse {Box--Cox} transformation.
\newblock \emph{Axioms}, 15\penalty0 (7):\penalty0 519, 2026.
\newblock \doi{10.3390/axioms15070519}.
\newblock 10 July 2026, Section 2, Theorem 1.

\bibitem[Belrose et~al.(2023)Belrose, Schneider-Joseph, Ravfogel, Cotterell, Raff, and Biderman]{p03b-belrose2023}
Nora Belrose, David Schneider-Joseph, Shauli Ravfogel, Ryan Cotterell, Edward Raff, and Stella Biderman.
\newblock {LEACE}: Perfect linear concept erasure in closed form.
\newblock In \emph{Advances in Neural Information Processing Systems}, volume~36, 2023.
\newblock \doi{10.52202/075280-2884}.
\newblock Revised preprint arXiv:2306.03819v4 (2025).

\bibitem[Jin et~al.(2026)Jin, Dong, Li, and Chou]{p03b-jin2026}
Tingan Jin, Shuhang Dong, Haosong Li, and Chung-Hsien Chou.
\newblock Iterative erasure count is not an affine-invariant concept dimension.
\newblock \url{https://arxiv.org/abs/2608.10566v1}, 2026.
\newblock 11 August 2026; Proposition 2, Theorems 1--2; \url{https://doi.org/10.48550/arxiv.2608.10566}.

\bibitem[Simai et~al.(2026)Simai, Ravfogel, and Shaham]{p03b-simai2026}
Idan Simai, Shauli Ravfogel, and Uri Shaham.
\newblock Principled nonlinear concept erasure and steering.
\newblock \url{https://arxiv.org/abs/2610.32516v1}, 2026.
\newblock 23 October 2026; Theorem 1, Proposition 1, Appendices A.2--A.3; \url{https://doi.org/10.48550/arxiv.2610.32516}.

\bibitem[Panaretos and Zemel(2019)]{p03b-panaretos2019}
Victor~M. Panaretos and Yoav Zemel.
\newblock Statistical aspects of wasserstein distances.
\newblock \emph{Annual Review of Statistics and Its Application}, 6:\penalty0 405--431, 2019.
\newblock \doi{10.1146/annurev-statistics-030718-104938}.
\newblock Section 2.3; \url{https://arxiv.org/abs/1806.05500v3}.

\bibitem[Bubenik and Elchesen(2022)]{p03b-bubenik2022}
Peter Bubenik and Alex Elchesen.
\newblock Universality of persistence diagrams and the bottleneck and wasserstein distances.
\newblock \emph{Computational Geometry}, 105--106:\penalty0 101882, 2022.
\newblock \doi{10.1016/j.comgeo.2022.101882}.

\bibitem[Bubenik and Elchesen(2026)]{p03b-bubenik2026}
Peter Bubenik and Alex Elchesen.
\newblock Relative optimal transport.
\newblock \emph{Studia Mathematica}, 290\penalty0 (2):\penalty0 121--170, 2026.
\newblock \doi{10.4064/sm250522-6-5}.
\newblock arXiv:2411.05678v3, 6 April 2026; journal published online 1 September 2026.

\bibitem[Erramilli(2026)]{p03b-erramilli2026}
Vijay Erramilli.
\newblock Mechanistic tomography: Designed measurement for control-oriented interpretability.
\newblock \url{https://arxiv.org/abs/2608.19338v1}, 2026.
\newblock 19 August 2026; Eqs. (3)--(6), (12), Appendices D--F; \url{https://doi.org/10.48550/arxiv.2608.19338}.

\bibitem[Janizek et~al.(2021)Janizek, Sturmfels, and Lee]{p03b-janizek2021}
Joseph~D. Janizek, Pascal Sturmfels, and Su-In Lee.
\newblock Explaining explanations: Axiomatic feature interactions for deep networks.
\newblock \emph{Journal of Machine Learning Research}, 22\penalty0 (104):\penalty0 1--54, 2021.
\newblock URL \url{https://www.jmlr.org/papers/v22/20-1223.html}.

\bibitem[Vaidyanathan et~al.(2026)Vaidyanathan, Arbour, Mueller, Niekum, and Jensen]{p03b-vaidyanathan2026}
Sankaran Vaidyanathan, David Arbour, Aaron Mueller, Scott Niekum, and David Jensen.
\newblock The curse of multiple mediators: Hidden interaction effects in activation patching.
\newblock \url{https://arxiv.org/abs/2606.27510}, 2026.
\newblock Proposition 3.1, Theorems 3.2 and 4.1, Appendix A; \url{https://doi.org/10.48550/arxiv.2606.27510}.

\bibitem[Baligar(2026)]{p03b-baligar2026}
Yash Baligar.
\newblock Float32-induced distortion in activation patching: Precision floors and displacement-dependent endpoint-curvature error.
\newblock \emph{Computation}, 14\penalty0 (9):\penalty0 212, 2026.
\newblock \doi{10.3390/computation14090212}.

\bibitem[Ji et~al.(2026)Ji, Wang, and Sun]{p03b-ji2026}
Ethan Ji, Wei Wang, and Yizhou Sun.
\newblock Bridging singular learning theory and mechanistic interpretability at the billion-parameter scale.
\newblock \url{https://arxiv.org/abs/2611.00640v1}, 2026.
\newblock Appendix B.4, equation (38); \url{https://doi.org/10.48550/arxiv.2611.00640}.

\bibitem[Olivieri and P{\'e}rez~Rodr{\'i}guez(2026)]{p03b-olivieri2026field}
David~N. Olivieri and Antonio~F. P{\'e}rez~Rodr{\'i}guez.
\newblock Transformer field theory: A response-theoretic approach to mechanistic interpretability.
\newblock \url{https://arxiv.org/abs/2605.25225v2}, 2026.
\newblock Version 2, 11 June 2026; \url{https://doi.org/10.48550/arxiv.2605.25225}.

\bibitem[Hatua(2026)]{p03b-hatua2026}
Amartya Hatua.
\newblock When verbalization is not introspection: Causal tests for internal-state reporting.
\newblock \url{https://arxiv.org/abs/2612.07921v2}, 2026.
\newblock Version 2, 7 December 2026; \url{https://doi.org/10.48550/arxiv.2612.07921}.

\bibitem[Nair(2013)]{b7-nair}
Girish~N. Nair.
\newblock A nonstochastic information theory for communication and state estimation.
\newblock \emph{IEEE Transactions on Automatic Control}, 58\penalty0 (6):\penalty0 1497--1510, 2013.
\newblock \doi{10.1109/tac.2013.2241491}.
\newblock \url{https://arxiv.org/abs/1112.3471v5}.

\bibitem[Shannon(1956)]{b7-shannon}
Claude~E. Shannon.
\newblock The zero error capacity of a noisy channel.
\newblock \emph{IRE Transactions on Information Theory}, 2\penalty0 (3):\penalty0 8--19, 1956.
\newblock \url{https://doi.org/10.1109/TIT.1956.1056798}.

\bibitem[Lenz et~al.(2023)Lenz, Bitar, Wachter-Zeh, and Yaakobi]{b7-lenz}
Andreas Lenz, Rawad Bitar, Antonia Wachter-Zeh, and Eitan Yaakobi.
\newblock Function-correcting codes, 2023.
\newblock \url{https://arxiv.org/abs/2102.03094v3}; \url{https://doi.org/10.48550/arxiv.2102.03094}.

\bibitem[Wei et~al.(2024)Wei, Xu, and Ge]{b7-wei}
Hengjia Wei, Min Xu, and Gennian Ge.
\newblock Linear network coding for robust function computation and its applications in distributed computing, 2024.
\newblock \url{https://arxiv.org/abs/2409.10854v1}; \url{https://doi.org/10.48550/arxiv.2409.10854}.

\bibitem[Zhou and Fu(2026)]{b7-zhou}
Qin Zhou and Fang-Wei Fu.
\newblock Coding bounds for robust network function computation, 2026.
\newblock \url{https://arxiv.org/abs/2612.13139v1}; \url{https://doi.org/10.48550/arxiv.2612.13139}.

\bibitem[Sun and Toneva(2026)]{p03b-sun2026}
Alan Sun and Mariya Toneva.
\newblock Tracking equivalent mechanistic interpretations across neural networks.
\newblock \url{https://arxiv.org/abs/2603.30002v1}, 2026.
\newblock 31 March 2026; \url{https://doi.org/10.48550/arxiv.2603.30002}.

\bibitem[Dhor and Chen(2026)]{p03b-dhor2026}
Ashim Dhor and Pin-Yu Chen.
\newblock Intrinsic structure: Spectral identifiability for mechanistic interpretability, 2026.
\newblock URL \url{https://arxiv.org/abs/2608.10172}.
\newblock \url{https://doi.org/10.48550/arxiv.2608.10172}.

\bibitem[Heinzerling and Inui(2026)]{p03b-heinzerling2026}
Benjamin Heinzerling and Kentaro Inui.
\newblock Linear? representation? hypothesis?
\newblock \url{https://arxiv.org/abs/2612.06321v1}, 2026.
\newblock 3 December 2026; Section 2, Appendix B; \url{https://doi.org/10.48550/arxiv.2612.06321}.

\bibitem[Sutter et~al.(2026)Sutter, Yao, Boguraev, Minder, Di~Maio, Hofmann, Mahowald, and Pimentel]{p03b-sutter2026}
Denis Sutter, Qing Yao, Sasha Boguraev, Julian Minder, Antonio Di~Maio, Thomas Hofmann, Kyle Mahowald, and Tiago Pimentel.
\newblock Parasite features: Causal abstraction through spurious pathways.
\newblock \url{https://arxiv.org/abs/2611.26711v1}, 2026.
\newblock Section 5, Theorem 1, Appendix B; \url{https://doi.org/10.48550/arxiv.2611.26711}.

\bibitem[Saulus et~al.(2026)Saulus, Lacoste-Julien, and Sridhar]{p03b-saulus2026}
Th{\'e}o Saulus, Simon Lacoste-Julien, and Dhanya Sridhar.
\newblock Unsupervised causal abstractions discovery.
\newblock \url{https://arxiv.org/abs/2606.19594v1}, 2026.
\newblock 17 June 2026; Theorems 1--2, Assumptions 2--4, Lemma 4; \url{https://doi.org/10.48550/arxiv.2606.19594}.

\bibitem[Li et~al.(2025)Li, Kaba, and Ravanbakhsh]{p03b-likaba2025}
Xiusi Li, S{\'e}kou-Oumar Kaba, and Siamak Ravanbakhsh.
\newblock On the identifiability of causal abstractions.
\newblock \url{https://arxiv.org/abs/2503.10834v1}, 2025.
\newblock Theorem 3.1 and Appendix C; published in PMLR 258, pp. 3241--3249; \url{https://doi.org/10.48550/arxiv.2503.10834}.

\bibitem[M{\'e}loux et~al.(2025)M{\'e}loux, Portet, Maniu, and Peyrard]{p03b-meloux2025}
Maxime M{\'e}loux, Fran{\c c}ois Portet, Silviu Maniu, and Maxime Peyrard.
\newblock Everything, everywhere, all at once: Is mechanistic interpretability identifiable?
\newblock In \emph{International Conference on Learning Representations}, 2025.
\newblock Author order as in full conference paper and arXiv v1.

\bibitem[Gneiting and Raftery(2007)]{ltint-training-gneiting2007}
Tilmann Gneiting and Adrian~E. Raftery.
\newblock Strictly proper scoring rules, prediction, and estimation.
\newblock \emph{Journal of the American Statistical Association}, 102\penalty0 (477):\penalty0 359--378, 2007.
\newblock \doi{10.1198/016214506000001437}.

\bibitem[Karimi et~al.(2016)Karimi, Nutini, and Schmidt]{ltint-training-karimi2016}
Hamed Karimi, Julie Nutini, and Mark Schmidt.
\newblock Linear convergence of gradient and proximal-gradient methods under the {Polyak--Lojasiewicz} condition.
\newblock In \emph{ECML PKDD}, 2016.
\newblock \doi{10.1007/978-3-319-46128-1_50}.
\newblock URL \url{https://arxiv.org/abs/1608.04636}.

\bibitem[Lee et~al.(2016)Lee, Simchowitz, Jordan, and Recht]{ltint-training-lee2016}
Jason~D. Lee, Max Simchowitz, Michael~I. Jordan, and Benjamin Recht.
\newblock Gradient descent only converges to minimizers.
\newblock In \emph{Proceedings of the 29th Conference on Learning Theory}, volume~49 of \emph{PMLR}, pages 1246--1257, 2016.
\newblock URL \url{https://proceedings.mlr.press/v49/lee16.html}.

\bibitem[Fukumizu and Amari(2000)]{ltint-training-fukumizu2000}
Kenji Fukumizu and Shun-ichi Amari.
\newblock Local minima and plateaus in hierarchical structures of multilayer perceptrons.
\newblock \emph{Neural Networks}, 13\penalty0 (3):\penalty0 317--327, 2000.
\newblock \doi{10.1016/S0893-6080(00)00009-5}.

\bibitem[Du et~al.(2023)Du, Torroba~Hennigen, Pimentel, Meister, Eisner, and Cotterell]{ltint-training-du2023}
Li~Du, Lucas Torroba~Hennigen, Tiago Pimentel, Clara Meister, Jason Eisner, and Ryan Cotterell.
\newblock A measure-theoretic characterization of tight language models.
\newblock In \emph{Proceedings of the 61st Annual Meeting of the Association for Computational Linguistics (Volume 1: Long Papers)}, pages 9744--9770, 2023.
\newblock \doi{10.18653/v1/2023.acl-long.543}.
\newblock URL \url{https://aclanthology.org/2023.acl-long.543/}.

\bibitem[Hutter(2003)]{ltint-training-hutter2003}
Marcus Hutter.
\newblock Optimality of universal {Bayesian} sequence prediction for general loss and alphabet.
\newblock \emph{Journal of Machine Learning Research}, 4:\penalty0 971--1000, 2003.
\newblock URL \url{https://www.jmlr.org/papers/v4/hutter03a.html}.

\bibitem[Fedotov et~al.(2003)Fedotov, Harremoes, and Topsoe]{ltint-training-fedotov2003}
Alexei~A. Fedotov, Peter Harremoes, and Flemming Topsoe.
\newblock Refinements of {Pinsker's} inequality.
\newblock \emph{IEEE Transactions on Information Theory}, 49\penalty0 (6):\penalty0 1491--1498, 2003.
\newblock \doi{10.1109/TIT.2003.811927}.

\bibitem[Garling(n.d.)]{ltint-training-garling2007}
D.~J.~H. Garling.
\newblock Isoperimetry and concentration of measure.
\newblock Lecture notes, n.d.
\newblock URL \url{https://eclass.uoa.gr/modules/document/file.php/MATH506/04.%20%CE%92%CE%BF%CE%B7%CE%B8%CE%AE%CE%BC%CE%B1%CF%84%CE%B1/Garling_%20Isoperimetry%20and%20concentration%20of%20measure.pdf}.
\newblock Undated copy, Section 3.6, Theorem 3.6.1, p. 68.

\bibitem[Br{\"o}cker(2009)]{c4-broecker}
Jochen Br{\"o}cker.
\newblock Reliability, sufficiency, and the decomposition of proper scores.
\newblock \emph{Quarterly Journal of the Royal Meteorological Society}, 135:\penalty0 1512--1519, 2009.
\newblock \doi{10.1002/qj.456}.
\newblock \url{https://arxiv.org/abs/0806.0813}.

\bibitem[Perez-Lebel et~al.(2023)Perez-Lebel, Le~Morvan, and Varoquaux]{c4-perez}
Alexandre Perez-Lebel, Marine Le~Morvan, and Ga{\"e}l Varoquaux.
\newblock Beyond calibration: Estimating the grouping loss of modern neural networks.
\newblock In \emph{ICLR}, 2023.
\newblock \url{https://arxiv.org/abs/2210.16315}.

\bibitem[Charpentier and {Fernandes Machado}(2026)]{c4-charpentier}
Arthur Charpentier and Agathe {Fernandes Machado}.
\newblock Decomposing probabilistic scores: Reliability, information loss and uncertainty.
\newblock \url{https://arxiv.org/abs/2603.15232}, 2026.
\newblock \url{https://doi.org/10.48550/arxiv.2603.15232}.

\bibitem[Silva et~al.(2024)Silva, Faraggi, Ramirez, Egana, and Pavez]{g10-silva2024}
Jorge~F. Silva, Victor Faraggi, Camilo Ramirez, Alvaro Egana, and Eduardo Pavez.
\newblock Understanding encoder-decoder structures in machine learning using information measures.
\newblock \url{https://arxiv.org/abs/2405.20452v1}, 2024.
\newblock \url{https://doi.org/10.48550/arxiv.2405.20452}.

\bibitem[Zegers(2015)]{c4-zegers}
Pablo Zegers.
\newblock Fisher information properties.
\newblock \emph{Entropy}, 17:\penalty0 4918--4939, 2015.
\newblock \url{https://doi.org/10.3390/e17074918}.

\bibitem[Slonim and Tishby(1999)]{c4-slonim}
Noam Slonim and Naftali Tishby.
\newblock Agglomerative information bottleneck.
\newblock In \emph{Advances in Neural Information Processing Systems 12}, pages 617--623, 1999.

\bibitem[Geiger et~al.(2024)Geiger, Wu, Potts, Icard, and Goodman]{c5-geiger-das}
Atticus Geiger, Zhengxuan Wu, Christopher Potts, Thomas Icard, and Noah~D. Goodman.
\newblock Finding alignments between interpretable causal variables and distributed neural representations.
\newblock In \emph{Conference on Causal Learning and Reasoning}, volume 236 of \emph{PMLR}, 2024.
\newblock \href{https://arxiv.org/abs/2303.02536}{arXiv:2303.02536}.

\bibitem[Eckart and Young(1936)]{c4-ey}
Carl Eckart and Gale Young.
\newblock The approximation of one matrix by another of lower rank.
\newblock \emph{Psychometrika}, 1:\penalty0 211--218, 1936.
\newblock \url{https://doi.org/10.1007/BF02288367}.

\bibitem[Yang et~al.(2018)Yang, Dai, Salakhutdinov, and Cohen]{c4-yang}
Zhilin Yang, Zihang Dai, Ruslan Salakhutdinov, and William~W. Cohen.
\newblock Breaking the softmax bottleneck: A high-rank {RNN} language model.
\newblock In \emph{ICLR}, 2018.
\newblock \url{https://arxiv.org/abs/1711.03953}.

\bibitem[Duvenaud et~al.(2016)Duvenaud, Maclaurin, and Adams]{c4-duvenaud}
David Duvenaud, Dougal Maclaurin, and Ryan~P. Adams.
\newblock Early stopping as nonparametric variational inference.
\newblock In \emph{Proceedings of the 19th International Conference on Artificial Intelligence and Statistics}, volume~51 of \emph{Proceedings of Machine Learning Research}, 2016.
\newblock \url{https://proceedings.mlr.press/v51/duvenaud16.html}.

\bibitem[Chen et~al.(2018)Chen, Rubanova, Bettencourt, and Duvenaud]{c4-chen}
Ricky T.~Q. Chen, Yulia Rubanova, Jesse Bettencourt, and David Duvenaud.
\newblock Neural ordinary differential equations.
\newblock In \emph{Advances in Neural Information Processing Systems}, volume~31, 2018.
\newblock \url{https://arxiv.org/abs/1806.07366}.

\bibitem[Riegler et~al.(2018)Riegler, Koliander, and B{\"o}lcskei]{c4-riegler}
Erwin Riegler, G{\"u}nther Koliander, and Helmut B{\"o}lcskei.
\newblock Rate-distortion theory for general sets and measures.
\newblock \url{https://arxiv.org/abs/1804.08980}, 2018.
\newblock \url{https://doi.org/10.48550/arxiv.1804.08980}.

\bibitem[Absil et~al.(2005)Absil, Mahony, and Andrews]{c4-absil}
P.-A. Absil, R.~Mahony, and B.~Andrews.
\newblock Convergence of the iterates of descent methods for analytic cost functions.
\newblock \emph{SIAM Journal on Optimization}, 16:\penalty0 531--547, 2005.
\newblock \url{https://doi.org/10.1137/040605266}.

\bibitem[Alcalde et~al.(2025)Alcalde, Fantuzzi, and Zuazua]{c4-alcalde}
Albert Alcalde, Giovanni Fantuzzi, and Enrique Zuazua.
\newblock Exact sequence interpolation with transformers.
\newblock \url{https://arxiv.org/abs/2502.02270}, 2025.
\newblock \url{https://doi.org/10.48550/arxiv.2502.02270}.

\bibitem[Liu et~al.(2020)Liu, Zhu, and Belkin]{c4-liu}
Chaoyue Liu, Libin Zhu, and Mikhail Belkin.
\newblock Loss landscapes and optimization in over-parameterized non-linear systems and neural networks.
\newblock \url{https://arxiv.org/abs/2003.00307}, 2020.
\newblock \url{https://doi.org/10.48550/arxiv.2003.00307}.

\bibitem[Wu et~al.(2024)Wu, Morris, and Levine]{c5-wu-precaching}
Wilson Wu, John~X. Morris, and Lionel Levine.
\newblock Do language models plan ahead for future tokens?
\newblock In \emph{Conference on Language Modeling (COLM)}, 2024.
\newblock \doi{10.52202/087200-0014}.
\newblock \href{https://arxiv.org/abs/2404.00859}{arXiv:2404.00859}.

\bibitem[Rofin et~al.(2026)Rofin, Naghiyev, and Hahn]{c5-rofin}
Mark Rofin, Jalal Naghiyev, and Michael Hahn.
\newblock Understanding the emergence of seemingly useless features in next-token predictors.
\newblock In \emph{International Conference on Learning Representations}, 2026.
\newblock \href{https://arxiv.org/abs/2603.14087}{arXiv:2603.14087}.

\bibitem[Jacot et~al.(2018)Jacot, Gabriel, and Hongler]{ltint-alg-jacot2018}
Arthur Jacot, Franck Gabriel, and Cl{\'e}ment Hongler.
\newblock Neural tangent kernel: Convergence and generalization in neural networks.
\newblock In \emph{Advances in Neural Information Processing Systems}, volume~31, 2018.
\newblock URL \url{https://arxiv.org/abs/1806.07572}.

\bibitem[Yu et~al.(2020)Yu, Kumar, Gupta, Levine, Hausman, and Finn]{ltint-alg-yu2020}
Tianhe Yu, Saurabh Kumar, Abhishek Gupta, Sergey Levine, Karol Hausman, and Chelsea Finn.
\newblock Gradient surgery for multi-task learning.
\newblock In \emph{Advances in Neural Information Processing Systems}, volume~33, 2020.
\newblock URL \url{https://arxiv.org/abs/2001.06782}.

\bibitem[Fukumizu et~al.(2019)Fukumizu, Yamaguchi, Mototake, and Tanaka]{c5-fukumizu}
Kenji Fukumizu, Shoichiro Yamaguchi, Yoh-ichi Mototake, and Mirai Tanaka.
\newblock Semi-flat minima and saddle points by embedding neural networks to overparameterization.
\newblock In \emph{Advances in Neural Information Processing Systems}, volume~32, 2019.
\newblock \href{https://papers.nips.cc/paper_files/paper/2019/file/a4ee59dd868ba016ed2de90d330acb6a-Paper.pdf}{NeurIPS}.

\bibitem[Mityagin(2015)]{c5-mityagin}
Boris~S. Mityagin.
\newblock The zero set of a real analytic function.
\newblock \href{https://arxiv.org/abs/1512.07276}{arXiv:1512.07276}, 2015.
\newblock \url{https://doi.org/10.48550/arxiv.1512.07276}.

\bibitem[Berger et~al.(1996)Berger, Della~Pietra, and Della~Pietra]{c5-berger}
Adam~L. Berger, Stephen~A. Della~Pietra, and Vincent~J. Della~Pietra.
\newblock A maximum entropy approach to natural language processing.
\newblock \emph{Computational Linguistics}, 22\penalty0 (1):\penalty0 39--71, 1996.
\newblock \href{https://aclanthology.org/J96-1002/}{ACL J96-1002}.

\bibitem[Srebro et~al.(2004)Srebro, Rennie, and Jaakkola]{ltint-alg-srebro2004}
Nathan Srebro, Jason Rennie, and Tommi Jaakkola.
\newblock Maximum-margin matrix factorization.
\newblock In \emph{Advances in Neural Information Processing Systems}, volume~17, 2004.
\newblock URL \url{https://proceedings.neurips.cc/paper/2004/file/e0688d13958a19e087e123148555e4b4-Paper.pdf}.

\bibitem[Li and Janson(2024)]{c5-li-janson}
Maximilian Li and Lucas Janson.
\newblock Optimal ablation for interpretability.
\newblock In \emph{Advances in Neural Information Processing Systems}, volume~37, 2024.
\newblock \doi{10.52202/079017-3468}.
\newblock \href{https://proceedings.neurips.cc/paper_files/paper/2024/hash/c55e6792923cc16fd6ed5c3f672420a5-Abstract-Conference.html}{NeurIPS 2024}.

\bibitem[Makelov et~al.(2024)Makelov, Lange, Geiger, and Nanda]{c5-makelov}
Aleksandar Makelov, Georg Lange, Atticus Geiger, and Neel Nanda.
\newblock Is this the subspace you are looking for? an interpretability illusion for subspace activation patching.
\newblock In \emph{International Conference on Learning Representations}, 2024.
\newblock \url{https://proceedings.iclr.cc/paper_files/paper/2024/file/70b8505ac79e3e131756f793cd80eb8d-Paper-Conference.pdf}.

\bibitem[Chen et~al.(2026)Chen, Zhang, and Feng]{g10-chen2026assembly}
Yuhan Chen, Yang Zhang, and Matthew Feng.
\newblock Latent assembly: Causal discovery and cross-task linking of executable operations in language models.
\newblock \url{https://arxiv.org/abs/2611.39310v1}, 2026.
\newblock \url{https://doi.org/10.48550/arxiv.2611.39310}.

\bibitem[McGrath et~al.(2023)McGrath, Rahtz, Kram{\'a}r, Mikulik, and Legg]{c5-mcgrath}
Thomas McGrath, Matthew Rahtz, J{\'a}nos Kram{\'a}r, Vladimir Mikulik, and Shane Legg.
\newblock The {Hydra} effect: Emergent self-repair in language model computations.
\newblock \href{https://arxiv.org/abs/2307.15771}{arXiv:2307.15771}, 2023.
\newblock \url{https://doi.org/10.48550/arxiv.2307.15771}.

\bibitem[Rushing and Nanda(2024)]{c5-rushing}
Cody Rushing and Neel Nanda.
\newblock Explorations of self-repair in language models.
\newblock In \emph{International Conference on Machine Learning}, 2024.
\newblock \href{https://arxiv.org/abs/2402.15390}{arXiv:2402.15390}.

\bibitem[Vandereycken(2013)]{ltint-alg-vandereycken2013}
Bart Vandereycken.
\newblock Low-rank matrix completion by riemannian optimization.
\newblock \emph{SIAM Journal on Optimization}, 23\penalty0 (2):\penalty0 1214--1236, 2013.
\newblock \doi{10.1137/110845768}.

\bibitem[Panageas and Piliouras(2017)]{ltint-alg-panageas2017}
Ioannis Panageas and Georgios Piliouras.
\newblock Gradient descent only converges to minimizers: Non-isolated critical points and invariant regions.
\newblock In \emph{8th Innovations in Theoretical Computer Science Conference}, pages 2:1--2:12, 2017.
\newblock \doi{10.4230/LIPIcs.ITCS.2017.2}.

\bibitem[Panaretos and Zemel(2020)]{c5-kr}
Victor~M. Panaretos and Yoav Zemel.
\newblock Optimal transport.
\newblock In \emph{An Invitation to Statistics in Wasserstein Space}. Springer, 2020.
\newblock \href{https://doi.org/10.1007/978-3-030-38438-8_1}{Chapter 1}.

\bibitem[Chen et~al.(2016)Chen, Goodfellow, and Shlens]{c5-chen-net2net}
Tianqi Chen, Ian Goodfellow, and Jonathon Shlens.
\newblock {Net2Net}: Accelerating learning via knowledge transfer.
\newblock In \emph{International Conference on Learning Representations}, 2016.
\newblock \href{https://arxiv.org/abs/1511.05641}{arXiv:1511.05641}.

\bibitem[Gesmundo and Maile(2023)]{c5-gesmundo}
Andrea Gesmundo and Kaitlin Maile.
\newblock Composable function-preserving expansions for transformer architectures.
\newblock \href{https://arxiv.org/abs/2308.06103}{arXiv:2308.06103}, 2023.
\newblock \url{https://doi.org/10.48550/arxiv.2308.06103}.

\bibitem[Ahmad et~al.(2026)Ahmad, Seth, and Sankarapu]{c5-ahmad}
Areeb Ahmad, Pratinav Seth, and Vinay~Kumar Sankarapu.
\newblock Every ablation is a dose: Counterweights and the semblance of self-repair.
\newblock \href{https://arxiv.org/abs/2610.02173}{arXiv:2610.02173}, 2026.
\newblock \url{https://doi.org/10.48550/arxiv.2610.02173}.

\bibitem[Gong et~al.(2026)Gong, Lu, Wang, Zhang, Wang, Zeng, Xiao, Yuen, and Lim]{c5-gong}
Zhiren Gong, He~Lu, Tiantong Wang, Yichi Zhang, Yixin Wang, Zihao Zeng, Ming Xiao, Chau Yuen, and Wei Yang~Bryan Lim.
\newblock Conditional co-ablation: Recovering self-repair backups in transformer circuits.
\newblock \href{https://arxiv.org/abs/2607.01940}{arXiv:2607.01940}, 2026.
\newblock \url{https://doi.org/10.48550/arxiv.2607.01940}.

\bibitem[Denis and Esposito(2006)]{p06-denis2006}
Fran{\c c}ois Denis and Yann Esposito.
\newblock Rational stochastic languages, 2006.
\newblock arXiv:cs/0602093; \url{https://doi.org/10.48550/arXiv.cs/0602093}.

\bibitem[Pawlak and Skowron(2007)]{p06-pawlak2007}
Zdzis{\l}aw Pawlak and Andrzej Skowron.
\newblock Rough sets and boolean reasoning.
\newblock \emph{Information Sciences}, 177\penalty0 (1):\penalty0 41--73, 2007.
\newblock \doi{10.1016/j.ins.2006.06.007}.
\newblock doi:10.1016/j.ins.2006.06.007.

\bibitem[Yao and Zhao(2009)]{p06-yao2009}
Yiyu Yao and Yan Zhao.
\newblock Discernibility matrix simplification for constructing attribute reducts.
\newblock \emph{Information Sciences}, 179\penalty0 (7):\penalty0 867--882, 2009.
\newblock \doi{10.1016/j.ins.2008.11.020}.
\newblock doi:10.1016/j.ins.2008.11.020.

\bibitem[Olteanu et~al.(2008)Olteanu, Koch, and Antova]{p06-olteanu2008}
Dan Olteanu, Christoph Koch, and Lyublena Antova.
\newblock World-set decompositions: Expressiveness and efficient algorithms.
\newblock \emph{Theoretical Computer Science}, 403:\penalty0 265--284, 2008.
\newblock \doi{10.1016/j.tcs.2008.05.004}.
\newblock arXiv:0705.4442, Proposition 10.

\bibitem[Fagin(1977)]{p06-fagin1977}
Ronald Fagin.
\newblock Multivalued dependencies and a new normal form for relational databases.
\newblock \emph{ACM Transactions on Database Systems}, 2\penalty0 (3):\penalty0 262--278, 1977.
\newblock \doi{10.1145/320557.320571}.

\bibitem[Bassan et~al.(2024)Bassan, Amir, and Katz]{p06-bassan2024}
Shahaf Bassan, Guy Amir, and Guy Katz.
\newblock Local vs. global interpretability: A computational complexity perspective, 2024.
\newblock arXiv:2406.02981v2; \url{https://doi.org/10.48550/arXiv.2406.02981}.

\bibitem[Cooper and Amgoud(2024)]{p06-cooper2024}
Martin~C. Cooper and Leila Amgoud.
\newblock Abductive explanations of classifiers under constraints: Complexity and properties, 2024.
\newblock arXiv:2409.12154v1; \url{https://doi.org/10.48550/arXiv.2409.12154}.

\bibitem[Ehrenborg and Hetyei(2006)]{p06-ehrenborg2006}
Richard Ehrenborg and G{\'a}bor Hetyei.
\newblock The topology of the independence complex.
\newblock \emph{European Journal of Combinatorics}, 27:\penalty0 906--923, 2006.
\newblock \doi{10.1016/j.ejc.2005.04.010}.

\bibitem[Reiter(1987)]{g10-reiter1987}
Raymond Reiter.
\newblock A theory of diagnosis from first principles.
\newblock \emph{Artificial Intelligence}, 32:\penalty0 57--95, 1987.
\newblock \doi{10.1016/0004-3702(87)90062-2}.

\bibitem[Zhang et~al.(2017)Zhang, Bengio, Hardt, Recht, and Vinyals]{p06-zhang2017}
Chiyuan Zhang, Samy Bengio, Moritz Hardt, Benjamin Recht, and Oriol Vinyals.
\newblock Understanding deep learning requires rethinking generalization.
\newblock In \emph{International Conference on Learning Representations}, 2017.
\newblock arXiv:1611.03530.

\bibitem[Kajitsuka and Sato(2024)]{p06-kajitsuka2024}
Tokio Kajitsuka and Issei Sato.
\newblock Are transformers with one layer self-attention using low-rank weight matrices universal approximators?
\newblock In \emph{International Conference on Learning Representations}, 2024.
\newblock arXiv:2307.14023.

\bibitem[Li et~al.(2026)]{p06-li2026}
Puyin Li et~al.
\newblock Bucketing the good apples: A method for diagnosing and improving causal abstraction, 2026.
\newblock arXiv:2605.02234v1; \url{https://doi.org/10.48550/arXiv.2605.02234}.

\bibitem[Maeda et~al.(2026)Maeda, Torii, Oseki, and Hidaka]{g10-maeda2026}
Akihiro Maeda, Takuma Torii, Yohei Oseki, and Shohei Hidaka.
\newblock Mathematical foundations of compositional language models: Learning as an inverse problem in representation theory for compositional generalization.
\newblock \emph{Transactions of the Japanese Society for Artificial Intelligence}, 41\penalty0 (4):\penalty0 AN40--A, 2026.
\newblock \doi{10.1527/tjsai.41-4_AN40-A}.
\newblock In Japanese.

\bibitem[Yang(2026)]{g10-yang2026}
Dekun Yang.
\newblock A calibrated test of internal action maps: State signals without global affine closure.
\newblock \url{https://arxiv.org/abs/2608.13626v1}, 2026.
\newblock \url{https://doi.org/10.48550/arxiv.2608.13626}.

\bibitem[Chang et~al.(2026)Chang, Park, Cho, Yang, Ko, Hwang, Won, Lee, Ahn, and Seo]{p07-chang2026}
Hoyeon Chang, Jinho Park, Hanseul Cho, Sohee Yang, Miyoung Ko, Hyeonbin Hwang, Seungpil Won, Dohaeng Lee, Youbin Ahn, and Minjoon Seo.
\newblock Characterizing pattern matching and its limits on compositional task structures.
\newblock \url{https://arxiv.org/abs/2505.20278v3}, 2026.
\newblock 2 March 2026; Section 7, Appendix H.4; \url{https://doi.org/10.48550/arxiv.2505.20278}.

\bibitem[Wang et~al.(2025)Wang, Nichani, Bietti, Damian, Hsu, Lee, and Wu]{pci-wang2025composition}
Zixuan Wang, Eshaan Nichani, Alberto Bietti, Alex Damian, Daniel Hsu, Jason~D. Lee, and Denny Wu.
\newblock Learning compositional functions with transformers from easy-to-hard data.
\newblock In \emph{Proceedings of the Thirty Eighth Conference on Learning Theory}, volume 291 of \emph{Proceedings of Machine Learning Research}, pages 5632--5711, 2025.
\newblock URL \url{https://proceedings.mlr.press/v291/wang25a.html}.

\bibitem[Weiss et~al.(2021)Weiss, Goldberg, and Yahav]{p07-weiss2021}
Gail Weiss, Yoav Goldberg, and Eran Yahav.
\newblock Thinking like transformers.
\newblock In \emph{Proceedings of the 38th International Conference on Machine Learning}, volume 139 of \emph{Proceedings of Machine Learning Research}, pages 11080--11090, 2021.
\newblock Appendix~B.1 cited from \url{https://arxiv.org/abs/2106.06981v2}.

\bibitem[Hayakawa and Sato(2025)]{p07-hayakawa2025}
Daichi Hayakawa and Issei Sato.
\newblock Theoretical analysis of hierarchical language recognition and generation by transformers without positional encoding.
\newblock In \emph{Proceedings of the 63rd Annual Meeting of the Association for Computational Linguistics (Volume 1: Long Papers)}, pages 30777--30834, 2025.
\newblock \doi{10.18653/v1/2025.acl-long.1488}.
\newblock Appendix G.1, Figure 5.

\bibitem[Lindner et~al.(2023)Lindner, Kram{\'a}r, Farquhar, Rahtz, McGrath, and Mikulik]{g10-lindner2023}
David Lindner, J{\'a}nos Kram{\'a}r, Sebastian Farquhar, Matthew Rahtz, Thomas McGrath, and Vladimir Mikulik.
\newblock Tracr: Compiled transformers as a laboratory for interpretability.
\newblock \url{https://arxiv.org/abs/2301.05062v5}, 2023.
\newblock \url{https://doi.org/10.48550/arxiv.2301.05062}.

\bibitem[Chen et~al.(2025)Chen, Liang, and Lin]{g10-chen2025positions}
Yang Chen, Yitao Liang, and Zhouchen Lin.
\newblock On the limitations and capabilities of position embeddings for length generalization.
\newblock \url{https://arxiv.org/abs/2510.04130v1}, 2025.
\newblock \url{https://doi.org/10.48550/arxiv.2510.04130}.

\bibitem[Tang et~al.(2026)Tang, Lake, and Jazayeri]{p07-tang2026}
Cheng Tang, Brenden Lake, and Mehrdad Jazayeri.
\newblock Circuit explained: How does a transformer perform compositional generalization.
\newblock \emph{PLOS ONE}, 21\penalty0 (2):\penalty0 e0340088, 2026.
\newblock \doi{10.1371/journal.pone.0340088}.

\bibitem[Lepori et~al.(2023)Lepori, Serre, and Pavlick]{p07-lepori2023}
Michael Lepori, Thomas Serre, and Ellie Pavlick.
\newblock Break it down: Evidence for structural compositionality in neural networks.
\newblock In \emph{Advances in Neural Information Processing Systems 36}, pages 42623--42660, 2023.
\newblock \doi{10.52202/075280-1848}.

\bibitem[Lieder and Griffiths(2020)]{ltint-lieder2020}
Falk Lieder and Thomas~L. Griffiths.
\newblock Resource-rational analysis: Understanding human cognition as the optimal use of limited computational resources.
\newblock \emph{Behavioral and Brain Sciences}, 43:\penalty0 e1, 2020.
\newblock \doi{10.1017/S0140525X1900061X}.

\bibitem[Gupta et~al.(2021)Gupta, Balakrishnan, and Ramdas]{p07-gupta2021}
Chirag Gupta, Sivaraman Balakrishnan, and Aaditya Ramdas.
\newblock Path length bounds for gradient descent and flow.
\newblock \emph{Journal of Machine Learning Research}, 22\penalty0 (68):\penalty0 1--63, 2021.
\newblock URL \url{https://jmlr.org/papers/v22/19-979.html}.

\bibitem[Bian and Abate(2017)]{ltint-alg-bian2017}
Gaoang Bian and Alessandro Abate.
\newblock On the relationship between bisimulation and trace equivalence in an approximate probabilistic context.
\newblock In \emph{Foundations of Software Science and Computation Structures}, pages 321--337, 2017.
\newblock \doi{10.1007/978-3-662-54458-7_19}.
\newblock URL \url{https://arxiv.org/abs/1701.04547}.

\bibitem[Robbins and Siegmund(1971)]{pci-robbins1971siegmund}
H.~Robbins and D.~Siegmund.
\newblock A convergence theorem for non negative almost supermartingales and some applications.
\newblock In J.~S. Rustagi, editor, \emph{Optimizing Methods in Statistics}, pages 233--257. Academic Press, New York, 1971.
\newblock \doi{10.1016/B978-0-12-604550-5.50015-8}.

\bibitem[Huh et~al.(2024)Huh, Cheung, Wang, and Isola]{ltint-huh2024}
Minyoung Huh, Brian Cheung, Tongzhou Wang, and Phillip Isola.
\newblock Position: The {Platonic Representation Hypothesis}.
\newblock In \emph{Proceedings of the 41st International Conference on Machine Learning}, volume 235 of \emph{Proceedings of Machine Learning Research}, pages 20617--20642. PMLR, 2024.
\newblock \url{https://proceedings.mlr.press/v235/huh24a.html}.

\bibitem[Fodor and Pylyshyn(1988)]{ltint-fodor1988}
Jerry~A. Fodor and Zenon~W. Pylyshyn.
\newblock Connectionism and cognitive architecture: A critical analysis.
\newblock \emph{Cognition}, 28\penalty0 (1--2):\penalty0 3--71, 1988.
\newblock \doi{10.1016/0010-0277(88)90031-5}.
\newblock \url{https://doi.org/10.1016/0010-0277(88)90031-5}.

\bibitem[Lake and Baroni(2023)]{ltint-lake2023}
Brenden~M. Lake and Marco Baroni.
\newblock Human-like systematic generalization through a meta-learning neural network.
\newblock \emph{Nature}, 623:\penalty0 115--121, 2023.
\newblock \doi{10.1038/s41586-023-06668-3}.
\newblock \url{https://doi.org/10.1038/s41586-023-06668-3}.

\bibitem[Lindvall(1992)]{p01-lindvall1992}
Torgny Lindvall.
\newblock \emph{Lectures on the Coupling Method}.
\newblock John Wiley \& Sons, New York, 1992.
\newblock Corrected republication: Dover, 2002.

\bibitem[Enderton(2001)]{p01-enderton2001}
Herbert~B. Enderton.
\newblock \emph{A Mathematical Introduction to Logic}.
\newblock Harcourt/Academic Press, New York, 2 edition, 2001.
\newblock \doi{10.1016/C2009-0-22107-6}.

\bibitem[Jing(2015)]{p03-jing2015}
Naihuan Jing.
\newblock Unitary and orthogonal equivalence of sets of matrices.
\newblock \url{https://arxiv.org/abs/1504.06790}, 2015.
\newblock \url{https://doi.org/10.48550/arxiv.1504.06790}.

\bibitem[Futorny et~al.(2017)Futorny, Horn, and Sergeichuk]{p03-futorny2017}
Vyacheslav Futorny, Roger~A. Horn, and Vladimir~V. Sergeichuk.
\newblock Specht's criterion for systems of linear mappings.
\newblock \url{https://arxiv.org/abs/1701.08826}, 2017.
\newblock \url{https://doi.org/10.48550/arxiv.1701.08826}.

\bibitem[Cordonnier et~al.(2020)Cordonnier, Loukas, and Jaggi]{p03-cordonnier2020}
Jean-Baptiste Cordonnier, Andreas Loukas, and Martin Jaggi.
\newblock On the relationship between self-attention and convolutional layers.
\newblock \url{https://arxiv.org/abs/1911.03584v2}, 2020.
\newblock \url{https://doi.org/10.48550/arxiv.1911.03584}.

\bibitem[Boardman(1967)]{p03-boardman1967}
J.~Michael Boardman.
\newblock Singularities of differentiable maps.
\newblock \url{https://doi.org/10.1007/BF02684585}, 1967.

\bibitem[Ghorbal and Platzer(2014)]{p03-ghorbal2014}
Khalil Ghorbal and Andr{\'e} Platzer.
\newblock Characterizing algebraic invariants by differential radical invariants.
\newblock In \emph{Tools and Algorithms for the Construction and Analysis of Systems}, volume 8413 of \emph{Lecture Notes in Computer Science}, pages 279--294, 2014.
\newblock \doi{10.1007/978-3-642-54862-8_19}.

\bibitem[Platzer and Tan(2020)]{p03-platzer2020}
Andr{\'e} Platzer and Yong~Kiam Tan.
\newblock Differential equation invariance axiomatization.
\newblock \emph{Journal of the ACM}, 67\penalty0 (1), 2020.
\newblock \doi{10.1145/3380825}.

\bibitem[Wilkie(1996)]{p03-wilkie1996}
A.~J. Wilkie.
\newblock Model completeness results for expansions of the ordered field of real numbers by restricted pfaffian functions and the exponential function.
\newblock \url{https://doi.org/10.1090/S0894-0347-96-00216-0}, 1996.

\bibitem[Gerbet and R{\"o}benack(2021)]{p03-ident2021}
Daniel Gerbet and Klaus R{\"o}benack.
\newblock An algebraic approach to identifiability.
\newblock \url{https://doi.org/10.3390/a14090255}, 2021.

\bibitem[Starchenko(n.d.)]{p03-starchenko}
Sergei Starchenko.
\newblock Notes on o-minimality.
\newblock \url{https://www.fields.utoronto.ca/programs/scientific/08-09/o-minimal/geometry/Starchenko2.pdf}, n.d.

\bibitem[Shitov(2019)]{p03-shitov2019}
Yaroslav Shitov.
\newblock An improved bound for the lengths of matrix algebras.
\newblock \emph{Algebra \& Number Theory}, 13\penalty0 (6):\penalty0 1501--1507, 2019.
\newblock \doi{10.2140/ant.2019.13.1501}.
\newblock \url{https://arxiv.org/abs/1807.09310}.

\bibitem[Sprung(2026)]{p03-sprung2026}
Florian~Ito Sprung.
\newblock A log-log saving for matrix-algebra length and terseness.
\newblock \url{https://arxiv.org/abs/2607.16679v2}, 2026.
\newblock arXiv:2607.16679v2, 24 July 2026; \url{https://doi.org/10.48550/arxiv.2607.16679}.

\bibitem[Ameli et~al.(2024)Ameli, Arefijamaal, and Arabyani~Neyshaburi]{p03b-ameli2024}
Ehsan Ameli, Ali~Akbar Arefijamaal, and Fahimeh Arabyani~Neyshaburi.
\newblock Excess of fusion frames: A comprehensive approach.
\newblock \url{https://arxiv.org/abs/2408.03179v2}, 2024.
\newblock Version 2, 19 October 2024; Definition 1, Eq. (2), Theorem 5; \url{https://doi.org/10.48550/arxiv.2408.03179}.

\bibitem[Mez{\H o}(2011)]{p03b-mezo2011}
Istv{\'a}n Mez{\H o}.
\newblock The r-bell numbers.
\newblock \emph{Journal of Integer Sequences}, 14:\penalty0 Article 11.1.1, 2011.
\newblock \url{https://cs.uwaterloo.ca/journals/JIS/VOL14/Mezo/mezo9.pdf}.

\bibitem[Palomar and Verd{\'u}(2008)]{c5-lautum}
Daniel~P. Palomar and Sergio Verd{\'u}.
\newblock Lautum information.
\newblock \emph{IEEE Transactions on Information Theory}, 54\penalty0 (3):\penalty0 964--975, 2008.
\newblock \doi{10.1109/tit.2007.915715}.

\bibitem[Sanford et~al.(2024)Sanford, Hsu, and Telgarsky]{c5-sanford}
Clayton Sanford, Daniel Hsu, and Matus Telgarsky.
\newblock One-layer transformers fail to solve the induction heads task.
\newblock \href{https://arxiv.org/abs/2408.14332}{arXiv:2408.14332}, 2024.
\newblock \url{https://doi.org/10.48550/arxiv.2408.14332}.

\bibitem[Sanford et~al.(2023)Sanford, Hsu, and Telgarsky]{c5-sanford2023}
Clayton Sanford, Daniel Hsu, and Matus Telgarsky.
\newblock Representational strengths and limitations of transformers.
\newblock In \emph{Advances in Neural Information Processing Systems}, volume~36, 2023.
\newblock \doi{10.52202/075280-1596}.
\newblock \href{https://arxiv.org/abs/2306.02896}{arXiv:2306.02896}.

\bibitem[Peng et~al.(2024)Peng, Narayanan, and Papadimitriou]{c5-peng}
Binghui Peng, Srini Narayanan, and Christos Papadimitriou.
\newblock On limitations of the transformer architecture.
\newblock \href{https://arxiv.org/abs/2402.08164}{arXiv:2402.08164}, 2024.
\newblock \url{https://doi.org/10.48550/arxiv.2402.08164}.

\bibitem[Choi et~al.(2011)Choi, Tan, Anandkumar, and Willsky]{c5-choi}
Myung~Jin Choi, Vincent Y.~F. Tan, Animashree Anandkumar, and Alan~S. Willsky.
\newblock Learning latent tree graphical models.
\newblock \emph{Journal of Machine Learning Research}, 12\penalty0 (49):\penalty0 1771--1812, 2011.
\newblock \href{https://www.jmlr.org/papers/v12/choi11b.html}{JMLR 12(49)}.

\bibitem[Zandieh et~al.(2023)Zandieh, Han, Daliri, and Karbasi]{p06-zandieh2023}
Amir Zandieh, Insu Han, Majid Daliri, and Amin Karbasi.
\newblock Kdeformer: Accelerating transformers via kernel density estimation.
\newblock In \emph{International Conference on Machine Learning}, 2023.
\newblock PMLR 202.

\end{thebibliography}
\endgroup
\end{document}